\documentclass[10pt]{article}
\let\articlecontentsline\addcontentsline
\usepackage[preprint]{tmlr}
\let\addcontentsline\articlecontentsline
\usepackage[utf8]{inputenc}
\usepackage[english]{babel}
\usepackage{amsmath,amssymb,mathtools,amsthm}
\usepackage{graphicx,booktabs,array,longtable,color}
\usepackage{mathrsfs}
\DeclareFontFamily{U}{rsfs}{\skewchar\font127}
\DeclareFontShape{U}{rsfs}{m}{n}{<-6>rsfs5<6-9>rsfs7<9->rsfs10}{}
\usepackage{float}
\usepackage{enumitem}
\usepackage{microtype,needspace,placeins,flafter,etoolbox}
\usepackage{xurl,hyperref,bookmark}
\hypersetup{
  pdftitle={A Mathematical Theory of Self-Transformation: Survival and Renewable Self-Revision in Physical Systems},
  pdfsubject={How finite reserves affect continued operation, repeated change and the capacity to change again},
  pdfauthor={Hossein Javidnia},
  pdfkeywords={Markov additive processes, reflected Brownian motion, finite storage, survival, renewable self-revision},
  hidelinks,bookmarksnumbered=true,bookmarksopen=false,pdfdisplaydoctitle=true,linktoc=all}
\bookmarksetup{depth=2}
\newcommand{\doi}[1]{\nolinkurl{#1}}

\newcommand{\CodeURL}{\href{https://github.com/hosseinjavidnia/renewable-self-revision}{\textcolor{blue}{GitHub~repository}}}
\theoremstyle{definition}

\newtheorem{thm}{Theorem}[section]
\newtheorem{prop}[thm]{Proposition}
\newtheorem{lem}[thm]{Lemma}
\newtheorem{cor}[thm]{Corollary}
\newtheorem{definition}[thm]{Definition}
\numberwithin{equation}{section}
\newtheorem{assumption}[thm]{Assumption}
\newtheorem{remark}[thm]{Remark}
\allowdisplaybreaks[1]
\AtBeginEnvironment{table}{\small\renewcommand{\arraystretch}{1.1}%
  \setlength{\abovecaptionskip}{1pt}\setlength{\belowcaptionskip}{9pt}}
\newcommand{\bookpart}[4]{%
  \FloatBarrier\par\Needspace{16\baselineskip}\addvspace{2\baselineskip}%
  \refstepcounter{part}\label{part:#1}%
  \addcontentsline{toc}{part}{\protect\numberline{\thepart}#2}%
  \section*{Part \thepart\quad #2}
  #3\par #4\par}

\newcommand{\E}{\mathbb E}
\newcommand{\R}{\mathbb R}
\newcommand{\one}{\mathbf 1}
\newcommand{\tr}{^{\mathsf T}}
\newcommand{\pr}{\operatorname{pr}}
\newcommand{\supp}{\operatorname{supp}}
\newcommand{\diag}{\operatorname{diag}}
\newcommand{\ran}{\operatorname{ran}}
\newcommand{\dlt}{\mathcal D}
\newcommand{\calW}{\mathcal W}
\newcommand{\law}{\mathcal C}
\newcommand{\Ind}[1]{\mathbf1_{\{#1\}}}
\newcommand{\kbt}{k_{\rm B}T}
\newcommand{\PP}{\mathbb P}
\newcommand{\KL}{\operatorname{KL}}
\newcommand{\dd}{\,\mathrm d}
\newcommand{\off}{\mathsf{off}}
\newcommand{\cat}{\mathsf C}
\newcommand{\ex}{\mathsf X}
\newcommand{\mat}[1]{\begin{pmatrix}#1\end{pmatrix}}
\newcommand{\Tcal}{\mathcal T}
\newcommand{\cA}{\mathcal A}
\newcommand{\cF}{\mathcal F}
\newcommand{\cC}{\mathcal C}
\newcommand{\fserv}{\mathsf F}
\newcommand{\Prob}{\mathbb P}
\newcommand{\TV}{\operatorname{TV}}
\newcommand{\Expect}{\mathbb E}
\newcommand{\calS}{\mathcal S}
\newcommand{\Pp}{\mathbb P}
\newcommand{\fl}{\mathsf F}
\newcommand{\tagt}{\mathsf T}

\title{A Mathematical Theory of Self-Transformation: Survival and Renewable Self-Revision in Physical Systems}
\author{
\name Hossein Javidnia
\email hossein.javidnia@dcu.ie \\
\addr School of Computing\\
Dublin City University\\
Dublin, Ireland
}

\begin{document}
\pdfbookmark[0]{A Mathematical Theory of Self-Transformation: Survival and Renewable Self-Revision in Physical Systems}{titlepage}
\maketitle
\begin{abstract}
A system can replace a vital component and keep working, yet exhaust the resources needed to replace it again. How does the requirement to remain ready for another change affect the probability of continued service? We study finite irreducible Markov systems with bounded, ordered transfers and access to fully funded reserves. At a revision rate selected by a finite exponential tilt, we compare service with and without storage constraints. Two tests determine whether the loss in log probability per operation can vanish as capacity grows, allowing the capacity to depend on the rate tolerance. When both tests hold and at least one inherited reserve balances on average but admits arbitrarily large drawdowns, the leading loss is inversely proportional to the square of capacity, even when we send the tolerance to zero at each fixed capacity. Its coefficient depends on how resource use and revision fluctuate together and on the region of reserve levels that pass a separate readiness test. The covariance may be singular. The readiness region is compact and convex, contains a neighbourhood of full stock and preserves readiness as stocks increase. Even when resource use and revision have identical marginal laws across two unconstrained designs, the leading costs under finite storage can differ fivefold. We also derive a test for whether the rate constraint adds to the leading cost. It combines the long-run covariance under the tilted law with the mean amount rejected at deposits on histories selected for service and readiness alone. For a catalytic compartment and a pair of systems that exchange resources, we derive the sequence of payments from assembly through learning and trace what each successor inherits. Exact calculations and simulations distinguish the probability of entering service, the duration of service and the frequency with which a working system is observed.
The code and Lean~4 proofs are available in the \CodeURL{}.
\end{abstract}

\clearpage
\pdfbookmark[0]{Table of Contents}{contents}
\newcommand{\contentscontinuation}{%
  \clearpage
  \section*{Table of Contents\quad{\normalfont\normalsize\itshape (continued)}}}
\begingroup
  \makeatletter
  \c@tocdepth=1\relax
  \setlength{\parskip}{0pt}
  \renewcommand*{\contentsname}{Table of Contents}
  \renewcommand*{\@pnumwidth}{2.4em}
  \renewcommand*{\@tocrmarg}{3.2em}
  \renewcommand*{\l@part}[2]{%
    \par\addvspace{13pt}%
    \begingroup\normalsize\sffamily\bfseries
      \renewcommand*{\numberline}[1]{\makebox[56pt][l]{Part~##1}}%
      \noindent#1\nobreak\hfill#2\par
    \endgroup\nobreak}
  \renewcommand*{\l@section}[2]{\addvspace{6pt}{\small\@dottedtocline{1}{16pt}{40pt}{#1}{#2}}}
  \makeatother
  \tableofcontents
\endgroup
\clearpage

\bookmarksetup{startatroot}
\setlength{\parskip}{3.35pt plus .8pt minus .55pt}
\section{Introduction}\label{intro}
Suppose a system replaces a component without interrupting service. How can we tell whether the new component has actually taken over the work? Even if it has, can the system still build and test another replacement? Both questions matter when the mechanism being replaced helps to make its own successor.

We call self-revision \emph{renewable} when a system changes the mechanism that sustains it and retains or restores the means to change again. At a fixed revision rate, we measure how finite storage reduces the log probability per step of staying in service and remaining ready to rebuild.
\subsection{Main contributions}
\begin{itemize}
\item \textbf{We distinguish repair, revision and renewal.} Tests before and after a change identify which part carries an indispensable role. We calculate the probability of repeated transfers by tracking the state and resources each successor inherits (Theorem~\ref{rV16}).
\item \textbf{Rejected deposits reveal when a prescribed rate costs extra.} Under the reference law for the target rate, selecting histories for service and readiness alone can bias the revision count. Projecting the mean rejected deposits using the long-run covariance detects exactly when the rate requirement adds a leading cost, even for correlated stores (Theorem~\ref{th:spill}). Section~\ref{num:spillpairs} compares the shortfall predicted from rejected deposits with the shortfall measured from revision counts on the same histories.
\item \textbf{We determine when the loss vanishes as capacity grows.} Every route starting with a fresh supply must meet its payments in order. Inherited reserves must have no mean net drain under the law selected by the revision rate. For the supply test at a prescribed rate, the capacity may depend on the rate tolerance. The tests are jointly necessary and sufficient (Theorems~\ref{th:inherit} and~\ref{th:front}).
\item \textbf{We derive an inverse-square law.} An inherited reserve is critical if it balances on average but admits arbitrarily large drawdowns. When both tests pass and at least one reserve is critical, the joint law predicts that doubling capacity cuts the leading loss in log probability per operation by three quarters (Theorem~\ref{main}).
\item \textbf{We quantify the cost of keeping a future option open.} We determine how much stock a system must retain to meet a reliability target for a future sequence of changes and how this requirement affects ordinary service (Theorem~\ref{future} and Corollary~\ref{multi}).
\item \textbf{The link between transactions and revisions matters.} Two designs with identical marginal laws of resource use and revisions can differ fivefold in leading cost (Theorem~\ref{tri}). For independent Brownian resource coordinates, observations near full stores reveal when a prescribed rate costs extra (Theorem~\ref{trace}).
\item \textbf{We construct two systems capable of repeated self-revision.} Starting from unselected sites, we prove a positive lower bound on the probability of assembly, learning and any prescribed finite number of correct reversals with renewed readiness (Theorems~\ref{emerge} and~\ref{d:I:th:main}). In the catalytic system a spare takes over an indispensable physical role. In the exchange pair a new routing rule governs the next payments. Only the former involves material replacement.
\item \textbf{Longer survival need not imply greater prevalence.} We follow a system from entry through actual revisions to a further test. Entry probabilities and time in each state determine which design is most often in service (Theorem~\ref{paths}, Corollary~\ref{tenure} and Theorem~\ref{d:th:joint}).
\end{itemize}
\noindent\textbf{The fivefold difference.} Two stores start full, each with capacity $B$ packets. At each step, one fair coin toss selects the store and a second, independent toss determines whether to withdraw or deposit one packet. An unfunded withdrawal ends service. Excess stock spills. The stores operate separately, but a repair crew can draw on both. Together they must hold at least $B$ packets at every step.

We require half of all operations to change a part in the long run. In the first design, a withdrawal at either store changes the part. The second design reverses this rule at one store. Changing the part there returns a packet from a separate supply included in the accounts, while keeping it consumes one. Without storage constraints, the designs have the same probabilities of a withdrawal, a deposit and a change. They differ in which transactions trigger a change.

We first let the number $n$ of steps tend to infinity and then let the tolerance on the fraction of changes tend to zero. As $B$ grows, the negative log probability per step of funding every withdrawal, retaining the joint reserve and achieving the prescribed frequency of changes is asymptotic to
\[
  \frac{5\pi^2}{4B^2}\quad\text{in the first design},\qquad
  \frac{\pi^2}{4B^2}\quad\text{in the second}.
\]
The second expression also gives the cost of readiness alone. In the first design, the number of changes fixes total net use, leaving little room for spills. In the second, it fixes the difference between the two net uses, so equal spill rates cancel in that difference.\par
\noindent\textbf{The general law.} Represent each successful operation by an edge in a finite irreducible graph. The edge records the order of payments and receipts, the destination of each reserve and a measurement, or \emph{mark}, such as the number of replacements. At each state, the probability of failure is one minus the sum of the outgoing edge probabilities. We call the average mark per step the \emph{current}. A vector of marks lets us prescribe several averages together. To study a target current, we reweight each edge exponentially according to its mark and use the Perron root and positive right eigenvector of the weighted matrix to obtain transition probabilities. For a current selected by a finite tilt, Theorem~\ref{main} gives the loss in the critical regime relative to the same current without storage constraints. Measured in natural log units per step, the loss is
\[
               B^{-2}\law(G,\Sigma)+o(B^{-2}).
\]
Here $G$ is a closed convex region of admissible deficits in capacity units. It contains a neighbourhood of full stock. If a deficit vector belongs to $G$, so does every smaller nonnegative vector, component by component. The long-run covariance $\Sigma$ of critical uses and revisions can be singular. The region comes from the test of future readiness. The transaction probabilities, payment order, routing and marks determine the covariance and the feasibility of the test. The coefficient $\law(G,\Sigma)$ measures the joint cost of service, readiness and the prescribed rate. Section~\ref{sec:worknew} relates this loss to work through a reversed experiment.\par
The proof depends on how much stock remains at the end of each run. Allowing a full refill between successive runs gives an upper bound on survival, expressed through Brownian motion reflected at full stock and stopped on leaving $G$. For the matching lower bound, we construct runs in which the closing stock of one run suffices to start the next. A common starting region makes this possible even when some marks are determined by the resource transfers.\par
Parts~\ref{part:cost} and~\ref{part:costproof} derive the cost of sustained service from the probabilities of individual operations. Parts~\ref{part:renewal} and~\ref{part:construction} derive those probabilities for two physical systems by tracing how each forms, learns and transfers a function. In particular, Proposition~\ref{gate} identifies what the learning rule protects once the system has paid for testing, and Corollary~\ref{grip} gives a sufficient condition for a strict advantage over a restricted class of alternatives. Part~\ref{part:occupation} then follows these systems from entry to removal. Parts~\ref{part:evidence} and~\ref{part:tables} compare the predictions with exact calculations and simulations. Part~\ref{part:basis} examines how to identify the individual whose continuity is at stake and how to test whether it can reconstruct a mechanism or acquire a new one. Two questions require particular care. Section~\ref{ext:222} tests proposed criteria for living status, and Section~\ref{ext:8106} specifies the additional assumptions needed to relate a physical self-model to experience.
\bookmarksetup{startatroot}
\Needspace{10\baselineskip}\section{Related work}\label{related}

A system may survive a disturbance, retain the ability to respond to another one, or rebuild the mechanism that makes a response possible. Different strands of the literature address each of these questions.
\subsection{Availability and survival}
Stochastic viability \citep{probReach} and repeated physical transformations \citep{orgConstructor} both distinguish present success from retaining a capability. In stochastic viability, one can choose a feedback rule to maximise the probability of remaining in a prescribed set. Studies of stochastic reachability and resilience quantify recovery from a disturbance and the time spent outside acceptable states \citep{orgReach,orgResilience}. We include the installed rule and the resources available to it in the transition law. A separate test identifies the states from which the system can meet a sequence of future demands with the required reliability. We then ask how quickly the probability of remaining in those states at every inspection decays.

\subsection{Which mechanism continues?}
Autopoiesis and closure of constraints ask how an organisation produces the components and conditions of its own operation \citep{orgVarela,orgMR,orgClosure}. Biological regulation and adaptive self-maintenance already distinguish sustaining an activity from modifying its enabling conditions \citep{orgRegulation,orgAdaptivity,orgRecursive}. Tracing material descent and tracing the persistence of information can identify different individuals \citep{orgIndividuality}. We fix the material boundary, test whether an installed carrier is indispensable under a specified load, and repeat the test after the transfer. Interventions on dependencies, as in the study of viability-relevant information \citep{orgSemantic}, are essential. A change in outward behaviour has several possible causes.

Chemical organisation and autocatalytic closure give complementary tests for producing the necessary components \citep{orgCOT,citeRaf,orgRAF}. A producible component can arrive too late. Its production can also exhaust the store that must finance its next replacement. The order of these events enters the probability law here. An account of ordinary recovery with the same physical states and the same responses to every intervention makes the same predictions (Theorem~\ref{nog}).

\subsection{Conditioned paths and reflected processes}
Positive eigenvectors and variational formulas for empirical flows are standard tools for conditioning Markov processes and evaluating long-run risk \citep{probTilt,probRisk}. Empirical measures under survival describe paths conditioned to stay in a set \citep{probErgodic}. Spectral results for local times, additive functionals and currents of reflected processes explain how tilting can change boundary conditions \citep{probLocal,probReflected,probCurrent,probJump,probMulti}. We mark operations before discarding excess receipts and let the tolerance tend to zero in the discrete process at each fixed capacity. The difficulty is to attain the diffusion bound even when a linear combination of marks forces a combination of spill rates to vanish.

\subsection{One store and several stores}
The deficit of a single store is a reflected walk. In a Brownian queue, avoiding loss gives one reflecting and one terminating boundary \citep{probQueue}. The two endpoint constants also appear in small deviations of a running maximum \citep{probFHS} and in slit models of directed polymers \citep{probSlit}. A prescribed current interpolates between them through a Robin eigenvalue. Applying the scalar formula store by store misses the cancellation in our opening example.

The inverse-square scale itself is familiar from small deviations and diffusive confinement \citep{probMogulskii,probDrawdown}. Energy-limited devices also face finite storage and memory constraints \citep{probMemory}. We require the system to pay for each operation in order while sustaining a prescribed current. Prescribing that current can change the leading confinement coefficient even when it costs nothing in the absence of storage constraints. The measurement in Theorem~\ref{th:spill} concerns the amounts actually rejected on the discrete histories. It accounts for serial dependence through the long-run covariance and requires no independent-store approximation.
The two finite-capacity factors follow from reflected and absorbed walks \citep{probReflectTriangle,probAbsorbTriangle}. The continuum spectrum is classical \citep{probTriangle}. We show which boundary the current selects. For general regions we combine a martingale limit \citep{probMartingale}, log concavity \citep{citePrekopa} and minimax \citep{probMinimax} with a return path that needs no fresh stock.

Storage under modulated supply \citep{probStorage} and workload reduction in queues \citep{probPool} provide two approaches to pooling. We compare sets of feasible paths under bounded imbalance. Section~\ref{sec:interact} treats fixed proportional loss and weak leakage on the diffusion time scale separately.

\subsection{When the system pays for its own replacement}
A repair can restore the old rule. Installing a new rule can exhaust the means to test its successor. In the Constructive Rehearsal (CR) protocol developed here, the incumbent maintains service while the system tests a replacement. To verify transfer, we interrupt the old and new bearers in turn under the same load. After the handoff, the new bearer supplies the indispensable service. In the exchange model the observable change is a new allocation of maintenance work.

Adaptive Functional Metaplasticity (AFM) bounds persistent learning under a functional protection constraint \citep{adaptAFM}. We develop a rule for Viability-Coupled Metaplasticity (VCM) that checks survival and physical margins after deducting the cost of observation. Predictive gain alone cannot certify survival to a deadline. Sections~\ref{d:block:3}--\ref{d:block:13} describe the trial, test for failure at each stage and derive the law of the next funded return. Section~\ref{software} links to the core implementation, which tracks resource use at each step. The general theorems apply to mechanisms that share the same operation probabilities, ordered transactions, routing, marks, access conditions and readiness tests.

Metaplasticity, persistent plasticity and projection against previous tasks have distinct experimental and mathematical precedents \citep{adaptBCM,adaptFusi,adaptDohare,adaptOGD,adaptGPM}. A confidence sequence can protect a data-dependent decision only with the sampling conditions and risk allocation that justify it \citep{adaptHoward,adaptShin}. In our models, taking a measurement consumes resources and can change which actions remain feasible. We therefore account for the experiment that produces the data, including trials that yield no observation but leave the system alive and facing a decision.

For comparison, stochastic thermodynamics relates path probabilities to time reversal and dissipation \citep{physEntropy,physExchange}. The loss we study compares constrained and unconstrained histories in the forward experiment. An energetic interpretation needs an independently calibrated work coordinate and its associated reverse law. Section~\ref{sec:worknew} states the conditions under which the two comparisons can be combined.

\bookpart{cost}{The cost of continued service}
  {The order of payments can make a change impossible even when the accounts balance at the end of an operation.}
  {We first take the operations as given. Their probabilities include the risk of failure. Each operation specifies where the reserves go, what counts as a change and which options must remain open. We measure time in steps and stocks in units of capacity. Sections~\ref{d:block:13} and~\ref{d:block:14} show how the transactions within a step give rise to this description in the physical models.}

\section{What has to be retained?}\label{sec:what}
A missed deadline can leave the individual intact. A successful operation can leave it unable to change again. To distinguish these outcomes, we specify the boundary of the system and trace its material continuity as parts change. We also specify the permitted supplies and controls, the service clock, the environmental law and the observation horizon. A declared energy supply can cross the boundary. An external device that chooses and installs the replacement would change whose capability the experiment measures.\par
\noindent\textit{Operational assay.}
Fix a distribution $\nu$ of fresh challenges, a deadline, a budget and a response the system can already execute. For a starting state $s$, the kernel $A$ assigns probabilities to the end states of attempts that satisfy the time, payment and continuity requirements. Its row sum can be less than one because some attempts fail. To identify which part supplies a service, disable each candidate in turn before and after the transfer. If the experiment requires reuse, follow the output to the next test.

\begin{definition}[Three events on the same history]\label{loc:core-start-205}\label{I:def:event}
A service requires continuous support of the declared individual and delivery by the deadline $H$. Write $F_n$ for service through $n$ demands. A late cleanup can leave the last service intact. A ready return requires, by a second deadline $D\ge H$, the apparatus, records, clocks and work needed to attempt another operation. If there is a separate inlet, distinguish this instrument return from a fully funded return, which must also pay the next opening. A matched return requires the right action for the actual challenge and, on reversal, a correction, an assessed transfer where applicable and renewed evidence. Only a reversal of this kind earns a correct-turn mark. An informative test by itself earns no service.
\end{definition}

\begin{definition}[Constitutive role]\label{loc:core-start-209}\label{def:constitutive}
Fix the environment, supplies and boundary. Let $\mathcal C$ be the nonabsorbed states with that boundary and an operative or internally restartable route. Let $R_H(x;M)$ be the supremum, over admissible internal policies, of the probability of staying in $\mathcal C$ and reaching readiness by $H$ from $x$ with channels $M$ disabled. Assign zero if no policy is available. A currently available, internally maintained set $M$ has a constitutive role if $R_H(x;\varnothing)>0=R_H(x;M)$. Call such a set a disabling set and an inclusion-minimal one a \emph{cut}. Two redundant routes can form one cut. A staged candidate is protected if deleting it still permits success through the incumbent with positive probability.

If the set of admissible policies is finite and nonempty, some policy attains the supremum. Even when no policy attains it, a positive supremum guarantees a policy achieving more than half that value. Conversely, any policy with a positive success probability gives a positive supremum. The same existence test therefore applies in both cases. In a finite disabling set, any disabling subset of least cardinality is a cut.
\end{definition}

\begin{definition}[Reconstruction and revision]\label{loc:core-start-215}\label{def:reconstruction}
Both events require a set of finite, paid paths of positive total probability on the same material lineage. Reconstruction restores consumed parts of a route and its capacity for later restoration while the incumbent channel class keeps the role. In constructive revision the compartment does not divide. It builds and stages a dispensable candidate, obtains a registered informative test before commitment, transfers a constitutive role on that evidence and uses the successor's own reactions to restore staging and testing.
\end{definition}

To determine whether a repair \emph{restores} a capability, we test the apparatus after the last payment. A rebuilt catalyst, for example, can keep the present reaction going even when there is no fuel for another trial. We record separately whether the system installs a new bearer, restores the trial mechanism and has the resources to launch another trial. Sections~\ref{d:block:4} and~\ref{d:block:5} give the corresponding physical tests.

\begin{thm}[Counting funded handoffs]\label{loc:core-start-221}\label{rV16}
Let $X_t$ be the full strong Markov state at time $t$, including the next challenge, available work and learning records. An attempt leaves the idle ready set at launch. Any pending command, including a wait for the first reaction, belongs to the attempt and consumes the available time. Let $\tau^+$ be the time of the first return to readiness after initiation and $\tau_\dagger$ the time of failure. We record initiation, return and failure as stopping times. The record at return determines the event $E$ that the successor took over after assessment and restored the means of another attempt. For an initial state $x$ and a measurable set $A$ of ready states, the return kernel at deadline $D$ is
\[
 K_D(x,A)=\Pr_x\{\tau^+\le D,\ \tau^+<\tau_\dagger,\ X_{\tau^+}\in A,\ E\}.
\]
In a finite continuous-time chain with instantaneous paid initiation kernel $L$ into the attempt states, killed transient generator $T$ and successful first-arrival rates $B_0$, this is $L\int_0^D e^{tT}B_0\,dt$. Let $\mu$ be the initial distribution on ready states, written as a row, and $\one$ the column of ones. The number $N$ of consecutive funded handoffs satisfies
\[
 \Pr_\mu(N\ge n)=\mu K_D^n\one,\qquad
 \E_\mu N=\sum_{n\ge1}\mu K_D^n\one .
\]
Use ordered products for changing challenges or deadlines, with each kernel evaluated at the actual return state. In finite dimension, if the spectral radius $\rho(K_D)$ is below one, the mean is $\mu K_D(I-K_D)^{-1}\one$.
\end{thm}
\begin{proof}\label{loc:core-start-233}
Failures, late arrivals and incomplete transfers are absent from this subprobability. The finite chain has first-arrival density $Le^{tT}B_0$ on the counted branches. For general states use the hitting law itself. At each return, the strong Markov property gives the next factor evaluated at the state reached. Induction and the tail sum give both formulas, followed by the convergent matrix series in the last case.
\end{proof}

For the challenge kernel $A$ at state $s$, the row sum $c(s)=(A\one)(s)$ is the chance of passing one test. The score $(A_1\cdots A_m\one)(s)$ tests a specified sequence with inherited states and any intervening waits included. We fix the challenge family, reliability requirement and deadlines in advance. A single policy must apply to the whole family. It can act on the information available at each decision. We can evaluate each challenge separately or take the infimum of the scores across challenges. When the observed state is incomplete, condition on its physical history or report bounds. No observation used solely by the analyst is available to the system.

\noindent\textit{Unused capacity.} 
Let $K$ be the quiet substochastic kernel including all maintenance charges. Starting from distribution $u$, the probability of passing a challenge after $n$ quiet periods, conditional on service, is
\begin{equation}\label{oneprobe}
 C_n=\frac{uK^n c}{uK^n\one}.
\end{equation}
The denominator is the probability of service through $n$ and must be positive. To ask whether the option was available throughout, fix a minimum reliability $0<c_0\le1$. For the requirement $D=\{s:c(s)\ge c_0\}$, let $P_D$ be multiplication by $\one_D$. Continuous retention at every checkpoint has conditional probability
\begin{equation}\label{every}
 R_n(D)=\frac{u P_D(KP_D)^n\one}{uK^n\one}.
\end{equation}
Neither score requires an actual test during quiet service. We can run the test on separately prepared states. If testing disturbs the same history, its physical kernel belongs in the product. To enforce the requirement at intermediate substeps, we split the period or reject any word that violates it. One can replace $K$ by the actual service kernel including real changes. A single future test, retention throughout, and changing at a specified rate are three different observables.

For example, start in a ready state. At each quiet step, independently of the past, the system is ready with probability $a$ and unready otherwise. Service always succeeds. At every positive time $C_n=a$ for a deterministic ready-state test, whereas $R_n=a^n$. If loss of readiness is irreversible, the two events coincide for that test. We retain the denominator because the conditional score alone can conceal a fall in the probability of service.

For a finite chain with positive service factor, uninterrupted readiness has no exponential cost exactly when a maximising service block lies wholly in $D$ and can be reached without leaving $D$. If the service factor is zero, the reachable graph has no positive cycle. Beyond its longest path the denominator in \eqref{every} vanishes, so no conditional long-run comparison exists. A test on a single date can pass much more often. Section~\ref{d:S:probes} proves the criterion, treats rare actual requests and explains when loss of the components needed for reconstruction is irreversible.

\subsection{Resources and identifiability}\label{sec:cut}

\noindent\textit{Deriving a joint readiness region.} 
When several stages draw on common supplies, separate stock thresholds can count the same unit twice. A flow calculation avoids this problem. Let $s_i$ be available stocks and consider a finite acyclic schedule of $m$ mandatory stages. In stage $j$ the mechanism in charge can allocate divisible, compatible inputs $i\in N_j$ to a required amount $d_j$, all in common units after measured conversion. Earlier products activate later stages. No intermediate product replenishes the input stocks. An incumbent maintains service until the handoff and a successor must complete the restoration stages. We assume that all stages fit within the available time and first check for separate carriers. The mechanism can divide the inputs and has a preinstalled rule that reads the stocks and implements a feasible allocation within its budget. Without this ability, the flow calculation gives only an upper bound on feasibility.
\begin{equation}\label{hall}
  \text{The assay is fundable}\quad\Longleftrightarrow\quad
  \sum_{i\in\cup_{j\in J}N_j}s_i\ \ge\ \sum_{j\in J}d_j
               \qquad(J\subseteq\{1,\ldots,m\}).
\end{equation}
Indeed, connect a source to the stock nodes with capacities $s_i$, join compatible stocks to stages with unlimited capacity and join the stages to the sink with capacities $d_j$. Minimising over finite cuts for each set of stages on the sink side gives exactly \eqref{hall} by max-flow/min-cut \citep{citeFlow}. Realise the chosen flow in schedule order. The integral version follows for integer inputs and requirements. With ordered returns, test the actual schedule. For a store of capacity $B_i$ initially holding $s_i$, let $D_j$ denote the signed cumulative debit through substep $j$ and put $D_0=0$. The exact test is
\[
 D_j\le s_i,\qquad D_j-D_k\le B_i \quad(0\le k\le j)
\]
for each $j$. Indeed, iterating the update that subtracts a debit and caps a receipt gives stock $\min\{s_i-D_j,\min_{0\le k\le j}(B_i+D_k-D_j)\}$. Its first negative value is precisely a failed payment. A prefix test alone suffices when receipts can all be retained. For several stores, a single allocation must satisfy every test. Multiply a funding probability by a conditional reliability floor only on the same funded milestone. A feedback-dependent stochastic assay requires the actual $A$.

Write $s_i=B(1-x_i)$ and $d_j=B\delta_j+O(1)$. Equation~\eqref{hall} intersects the unit box of normalised deficits $x$ with linear half-spaces. Strict slack at full stock gives a neighbourhood of the origin in the nonnegative orthant. Adding internal restoration stages can cut off states where the first transfer alone would succeed. These shared demands give rise to the joint readiness region used below. Tests that scale with capacity require sufficient time and power. One way to provide them is to use $B$ parallel independent work sites in the prepared test fixture. A fixed-size test has $\delta_j=0$. The assay is counterfactual on quiet histories. Installed facilities and continuing upkeep are charged in both cases.

\begin{thm}[What a matched recovery model can reproduce]\label{loc:core-start-271}\label{nog}
Across all matched recovery mechanisms in this framework, endogenous construction alone imposes no strictly positive lower bound on either the extra loss or the extra work. Suppose the two initial laws admit a coupling on paired states with identical initial observations. If every allowed intervention at paired states has the same joint law of recorded outcomes and successor classes, with successors paired within each class, no statistic of the allowed histories can distinguish the two origins of reconstruction. This holds even when interventions are chosen adaptively.
\end{thm}
\begin{proof}\label{loc:core-start-274}
Include every recorded output, time, charge, material trace and class of successor in a step. Start with the initial coupling. Given the common history, use the same intervention policy, including any randomisation. The common joint kernel then gives the same distribution of the next report and successor class in both systems. Induction proves equality of finite history laws for any common experiment policy, hence of every path statistic. More generally a state-based recovery description can carry the full physical state, including the internal maker and its budget. It reproduces even measured causal cuts by construction. A result about externally distinguishable consequences cannot depend on the name of that description.

\par\noindent\textit{Two ways to activate a press.}\label{core:press} For a direct comparison, consider two seats in a chamber and a press that makes a new carrier. The installed carrier maintains support during the three ticks of each job. Supplies arrive first. The press needs one blank and three work packets, one each for activation, forming and the protected test with latching. Without activation or funding it waits out the job. Otherwise it spends the three packets and takes one blank even if the trial fails. Acceptance requires a working test, a setting matching the challenge and a working latch. An accepted spare goes into reserve. On an accepted replacement the other seat takes over, and the old carrier becomes scrap. A failed trial produces scrap and leaves the incumbent in place.

In one design the occupied seat activates the press. In the other a synchronised external contact supplies activation at the same price. With intact contacts, all branches agree on every job. Induction therefore gives identical records, including time, service, scrap and both inventories, for every input sequence. For $n$ successive matching replacement jobs with successful tests and latches, each supplying three packets and a blank, both stocks return to their initial values at every step and the totals are $3n$ packets used and $n$ carriers scrapped. In the first design, disabling the occupied contact alone prevents the next such transfer. After each transfer this minimal disabling set moves to the other seat. In the second design, cutting either seat contact leaves activation intact. Thus a real internal dependency can have zero excess work and zero observable effect in the intact experiment.
\end{proof}
Any model that can encode all the same physical restrictions can reproduce these predictions. Individual dependencies can still have measurable effects. To test one, interrupt the successor's production path while preserving present service and charges, compare the interruption with a sham at equal cost and then provide a separately accounted replacement supply. Measure future probe scores, with the timing and resource ledger held fixed. An effect removed by replacement locates a dependency. A model with the same dependency should predict the same effect.

For finite devices one can also test equivalence without a proposed state pairing \citep{orgWords,probTraceLaw}. For each available command $a$ and report $o$, form the block-diagonal matrix $M_{a,o}$ of the two joint report and transition matrices. Include timeouts, payment failures and a padding symbol after stopping. Augment both states by any common finite protocol controlling command access. Let the two initial rows be $\alpha,\beta$, with total dimension $d$, and set $w=(\alpha,-\beta)$. The difference in report probabilities for a fixed command string is $w M_{a_1,o_1}\cdots M_{a_j,o_j}\one$. The span of these product rows starts in dimension one and stops growing as soon as it is invariant under every letter, hence by length $d-1$. If all differences vanish through this length, they vanish at every length. A common adaptive protocol multiplies each report probability by the same factors for its successive command choices, conditional on any independent private seed. Integration and uniqueness on finite cylinders give equality of the entire observable laws. Conversely, any nonzero difference identifies a distinguishing experiment. The finite test requires exact probabilities and an interface through which the commands can be issued. A finite partition of a continuous readout tests only that partition.
\section{The path law at fixed capacity}\label{sec:principle}
The test of a future option now becomes a restriction on whole histories. We keep the original probabilities of successful edges, so a failed attempt reduces the total probability assigned to service. Section~\ref{d:S:flow} gives the corresponding entropy identity for general paths.

\noindent\textit{Exponential weights on successful paths.}
Resolve successful steps into edges $e:i\to j$ of weight $p_e>0$ with row sums at most one. Each edge records the whole attempt, timed checks and any restoration. For a finite state space, we include the stocks, hidden modes, irreversible losses and every required readiness check in this graph. For a reachable irreducible allowed block $M$ containing a positive cycle and bounded physical marks $J_e$, consider flows $x_e$ of total one with nonnegative entries and equal incoming and outgoing mass $x_i$ at each state. To favour histories with particular marks, multiply each edge weight by $\exp(t\tr J_e)$. Here $t$ is a real column of the same dimension as $J_e$. We call $t$ the tilt, or price, of the marks. It is a parameter of the probability calculation. For this tilt, let $M_t$ be the weighted matrix, $\rho$ its spectral radius and $A\tr$ the transpose of $A$. Terms of zero mass contribute zero. Then
\begin{equation}\label{flow}
 \log\rho(M_t)=
 \max_x\left\{t\tr\sum_e x_eJ_e-\sum_e x_e\log\frac{x_e}{x_i p_e}\right\},
 \qquad (M_t)_{ij}=\sum_{e:i\to j}p_e e^{t\tr J_e}.
\end{equation}
Let $h$ be a positive right Perron vector of $M_t$ and set $g(t)=\log\rho(M_t)$. The stochastic weights
\begin{equation}\label{q}
 q_e=p_e e^{t\tr J_e-g(t)}h_j/h_i
\end{equation}
give the maximum at their stationary flow. Substitution leaves $g$ minus a sum of row divergences. The eigenvector factors cancel by balance. The argument also applies to periodic chains.

\subsection{Which histories are possible?}\label{reachable}
The initial state need not be supplied free of charge. Let $\omega$ index a finite list of disjoint entries, each specifying a system and its initial state, and let $a_\omega(n)$ be its unconditional mass. We sum only over possible entries. For the rate calculation, we assume fixed support and
$a_\omega(n)=\exp\{-n\beta_\omega+o(n)\}$. Thus a small fixed entry probability has $\beta_\omega=0$, since its logarithm divided by time tends to zero. Allow one finite graph per entry, with actual memory, surviving stock, hard guards and failure losses already included. The graph and its edge weights stay fixed as $n$ varies. A terminal weight $g_i\in[0,1]$ is the probability of passing a further paid test from state $i$. Use $g_i=1$ for ordinary service. These state weights are separate from the log root $g(t)$.

For a class $\mathcal J$ of entries and a closed set $C$ of mean marks, write
\begin{equation}\label{eq:Z}
 Z_{\mathcal J}(n,\epsilon)=\sum_{\omega\in\mathcal J}a_\omega(n)
 \sum_{\pi:\,\omega,\,|\pi|=n}
 g_{\mathrm{end}(\pi)}\prod_e p_e^{n_e(\pi)}
 \one\!\left\{\operatorname{dist}_\infty\!\left(n^{-1}\sum_e n_e(\pi)J_e,C\right)\le\epsilon\right\}.
\end{equation}
The inner sum runs over paths from the specified start. The counts $n_e(\pi)$ include repeated traversals. Measured work and actual changes can be tested together. To include a bounded founding cost in a finite mean, we add that cost divided by $n$ to the corresponding coordinate, distinguishing entries by cost if necessary. This changes no shrinking-window exponent in the order below. Use finite measurement bins for a continuous mark. The system is fixed as we take powers of its transition matrix. Hidden states enter the calculation without becoming observations available to its controller.

\begin{thm}[Entry, actual changes and a further test]\label{loc:core-start-313}\label{paths}
At zero tolerance the desired event has positive mass exactly when a possible entry admits a path meeting the guards and mark constraint with a positive terminal weight. Its mass is \eqref{eq:Z}. Let $M$ be the least common multiple of the integers from one to the largest graph size, measured in vertices. For a residue $a$ modulo $M$, admit a balanced unit flow $x$ for $\omega$ only if a single positive walk from its start to a positive terminal weight visits every communicating component carrying its mass and has length $a$ modulo $M$. Then
\begin{equation}\label{eq:central}
 \Gamma_{\mathcal J,a}(C)=
 \max_{\omega\in\mathcal J}\ 
 \max_{\substack{x\ {\rm admitted}\\ \sum_e x_eJ_e\in C}}
 \left\{-\beta_\omega+\sum_{e:x_e>0}x_e\log\frac{p_e x_{o(e)}}{x_e}\right\},
\end{equation}
where $o(e)$ is the origin and an empty maximum is $-\infty$. This equals both the upper and lower limits of $n^{-1}\log Z_{\mathcal J}(n,\epsilon)$ along that residue, followed by $\epsilon\downarrow0$. Under the same restrictions, one class has a strict exponential advantage over another if and only if its maximum is strictly larger.
\end{thm}
\begin{proof}\label{loc:core-start-323}
The finite claim follows from nonnegativity. Fix an entry and counts. List the successive departures at each vertex. Since the lists and the start determine the path, there are at most $\prod_i n_i!/\prod_e n_e!$ possibilities, with $n_i$ the number of departures from $i$. The terminal weight is at most one. Stirling's bound at frequencies $x_e=n_e/n$ gives the objective in \eqref{eq:central} times $n$, up to $o(n)$ in log mass. There are at most $(n+1)^{|E|}$ count vectors on the finite edge set $E$. Each vertex imbalance is at most $1/n$ and intercomponent edges occur at most once. Along a maximising subsequence, fix the entry and component itinerary, including the endpoint. The limiting flow is balanced and has the required walk as witness. The entropy is continuous by expanding it in terms of $x_e\log p_e$, $x_i\log x_i$ and $x_e\log x_e$ with $0\log 0=0$. Compactness and then closedness as tolerances decrease give the upper bound, including the empty case.

For the converse, first take positive balanced integer counts on a strongly connected support. Fix a starting vertex $v$. Choose an in-tree directed to $v$ and reserve its edge at every other vertex for the last departure. This retains at least the fraction $\prod_{i\ne v}1/n_i$ of all lists. Following the lists can stop only at $v$ by balance. Any unused departures would form a balanced remainder. Following reserved edges from a vertex of that remainder would force an unused departure at $v$, a contradiction. Distinct lists give distinct tours. The matching log estimate therefore loses only $O(\log n)$ for these counts.

Fix an admissible walk. In each component of positive mass, insert tours at one vertex of the walk. Normalise the flow within that component, mix in a small circulation positive on every internal edge by averaging cycles, and approximate by a positive rational balanced flow on the rational circulation polytope. Use multiples of its denominator and of $M$ just below the prescribed proportions of the remaining length. Reduce one positive allocation by a fixed number of blocks to leave a sufficiently large bounded multiple of $M$. Each component period divides $M$, so the cyclic decomposition of its irreducible matrix supplies a return of that residual length at its insertion site. The finitely many possible fillers, connectors and endpoint tests cost only a fixed positive factor.

Insertion lengths are fixed, so the resulting paths can be decoded. Entropies add with the component weights because each weight cancels in $x_{o(e)}/x_e$. For any positive tolerance, choose approximations sufficiently close and then all lengths sufficiently large in the residue. Let the approximation errors and tolerance vanish. This proves the matching lower bound. An exact count can still be impossible. For instance, a path of odd length cannot average exactly half a change per step.
\end{proof}

With one fixed start, $C=\{r\}$ and all endpoints allowed, one can end inside the last component of positive mass and extend the walk to any residue there. Thus one maximises over flows on a single reachable chain of components. A tilt of a reducible matrix alone could mix inaccessible alternatives. With unrestricted marks \eqref{flow} recovers the largest accessible log root. A finite graph without a reachable cycle permits only bounded service.

Along the chosen residue, for $N_n=\exp\{\nu n+o(n)\}$ independent regions the probability of at least one success is $1-(1-Z)^{N_n}$, with $Z=Z_{\mathcal J}(n,\epsilon)$. It lies between $1-e^{-N_nZ}$ and $\min(1,N_nZ)$. At sufficiently small positive tolerance it tends to one or zero according as $\nu+\Gamma_{\mathcal J,a}$ is positive or negative. At equality the exact product matters. If $Z\to0$ and $N_nZ\to c$, the limit is $1-e^{-c}$.

\section{Which reserves reach the next operation?}\label{sec:data}\label{sec:transport}
A stock can pass to a new device even when the device that produced it has disappeared. Conversely, a device can remain in place while all its stored material is discarded. To follow the stock, we represent each successful operation by an edge in a graph. A sequence of edges forms a word. The analysis uses four assumptions.

\noindent\textit{H1. Successful operations.}  Write $P_{ij}=\sum_{e:i\to j}p_e$ for the successful transition matrix without the stock constraints and $o(e)$ for the source mode of edge $e$. Use a finite irreducible reference block with root $R=\rho(P)>0$ at equally spaced demands. Substochastic rows include actual failures. For a reducible device we analyse the reachable blocks with their actual entry laws. This is a hypothesis on a finite local law, testable even if continuation has never been observed. It does not impose a cycle of physically funded operations.

\noindent\textit{H2. Transport.}  State $i$ has a finite set of reserve ports. During $e$ a partial one-to-one map $\tau_e$ sends old reserves to successor ports. Unmapped remnants are discarded or become inaccessible. Unmatched new ports receive specified paid loads $b_{ev}\ge0$. This permits arbitrary selective losses, rerouting and changes in the number of stores. On an old port $v$ a finite ordered list of bounded withdrawals (positive) and deposits (negative) has total net use $Y_{ev}$ and largest prefix use $d_{ev}\ge0$, including the empty prefix. Assume a common bound $K$ on total absolute transfer and new loads. Routing takes place after all the listed transactions. New loads have their own production guards in the local law. Internal transfers of fixed packets act by matched withdrawals and receipts. Work has to be in the correct units at both ends. For carried stock, the units are interchangeable along a route. A different transfer efficiency can be represented by an explicit conversion charge when bounded independently of stock. Wholesale mixing, decay proportional to the contents and duplication of stock are outside this routing assumption.

Each capacity is $B$ in its channel units, or a fixed positive multiple by rescaling within each conserved family. Demands that overdraw a port kill that reference word. Receipts above $B$ spill immediately. All guards on variable stock are of this form. A minimum closing reserve is a debit followed by a refund, with its own readiness interpretation. Fixed local guards may be arbitrary. The list describes the transactions that would occur with sufficient funding. If a payment fails, execution stops at that point. This gives a monotone coupling on initial stocks and capacities for the same potential events.

\noindent\textit{H3. Access and scale.}  For the primary law, we take a fixed initial mode with fully funded reserves. Capacity, its fill, the charging time and all overhead are priced separately. For exponents at fixed $B$ it suffices to reach a dominating start through a paid operation of positive probability. For finite-age predictions, we include the cost of reaching that start. A large passive store has a fixed local interface with the same per-operation law and bounded cost. It need not be obtainable at fixed formation price. Uniform access is a substantive physical hypothesis. If a larger installation changes service or leakage, use its actual rows. Theorem~\ref{d:th:cover} gives tests for restricted initial supplies.

\noindent\textit{H4. Failure convention.} 
A shortage ends the counted service. In particular, every required trial must have enough resources at the time of each payment. We treat substitutions separately in Section~\ref{sec:alternatives}. The access assumption in H3 applies to the event of interest, including any readiness checks on the access path. A fixed positive entry probability preserves a long-time exponent at a given capacity. The uniform estimates below use the full start.

\subsection{Two tests from the local law}
The graph has one vertex for each pair (mode, port). We include every carried edge, with length $-Y_{ev}$, and a source edge of length $b_{ev}$ to each newly supplied port. No source edge is added for the arbitrary initial fill. Call vertices reachable from this source \emph{replaceable} and their complement \emph{inherited}. These words refer solely to stock ancestry. A changed mechanism can inherit stock. For replaceable vertices compute the shortest distances $m_v$ including $-\infty$ after negative circuits. The first test is
\begin{equation}\label{eq:cut}
             m_v\ \ge\ d_{ev}
       \qquad\text{for every outgoing event at a replaceable port, including discards}.
\end{equation}
We evaluate each guard in the source mode of its event. If the first supply cannot be produced, the local production law records a failure and the graph receives no new load. The graph uses only positive reference weights.

\noindent\textit{Mean use along an inherited route.} 
For the moment put $t=0$ in \eqref{q}. Choose $Ph=Rh$, $\ell^{\mathsf T} P=R\ell^{\mathsf T}$, $\ell^{\mathsf T} h=1$ with $h,\ell>0$. Put
\begin{equation}\label{eq:shadow}
 q_e=\frac{p_e h_j}{Rh_i},\qquad \pi_i=\ell_i h_i,\qquad
 \prod_{t=1}^n p_{e_t}=R^n\frac{h_{i_0}}{h_{i_n}}\prod_{t=1}^n q_{e_t}.
\end{equation}
The $q_e$ sum to one per row and have stationary mode law $\pi$. These weights use the local reference experiment. Equation~\eqref{eq:shadow} is the finite Perron change of measure \citep{probTilt}. It neither grants foresight nor requires sampling the surviving tail.

Label all inherited ports at the initial mode and carry the labels by $\tau$. The proof below shows that this gives a finite irreducible chain on reachable labelled modes $z$. Its transition probabilities are $q_e$. Let $\bar\pi$ denote its stationary law. Write $i(z)$ for the mode in state $z$. For each label $a$ let $Y_a$ be the use at its current port. The second test is
\begin{equation}\label{eq:line}
 \mu_a=\sum_z\bar\pi_z\sum_{e:o(e)=i(z)}q_eY_a(z,e)\ \le 0
 \qquad\text{for every inherited label }a .
\end{equation}
Thus positive use is a deficit. The initial choice of labels changes only the order of the tests. A carried label with a positive-total-use circuit in this graph can be exhausted by repetition. The remaining labels have bounded maximum drawdown of stock over all words.

\noindent\textit{Fluctuations.} 
For a carried label with $\mu_a<0$ and a positive-use circuit define $\alpha_a$ as the unique positive solution of
\begin{equation}\label{eq:alpha}
 \rho\left(\left[\sum_{e:z\to z'}q_e \exp(tY_a(z,e))\right]_{zz'}\right)=1,\qquad t=\alpha_a .
\end{equation}
Let $\alpha$ be their minimum, taking $+\infty$ for an empty list. For the vector $Y$ of zero-mean labels with positive-use circuits, solve
\begin{equation}\label{eq:poisson}\begin{aligned}
 (I-Q)u(z)&=\sum_{e:o(e)=i(z)} q_e Y(z,e),\quad
 \bar\pi^{\mathsf T} u=0,\\
 M_e&=Y(z,e)+u(z')-u(z),\quad
 S=\sum_{z,e}\bar\pi_z q_e M_e M_e^{\mathsf T} .\end{aligned}
\end{equation}
Here $u$ is a vector-valued function on the lifted states, $M_e$ the martingale increment and $Q$ the labelled transition matrix. The sum uses admissible edges. A nonempty vector defines the critical case. For Brownian motion $W$ of covariance $S$ per unit time started at zero, define the reflected deficit $\dlt_x$ from initial deficit $x$, the survival function $s$ and its rate $\chi$ by
\begin{align}
 \dlt_x(w)_a(t)&=x_a+w_a(t)-\min\{0,\inf_{0\le s\le t}(x_a+w_a(s))\},\label{eq:reflect}\\
 s(t)&=\Pr\{\max_{a,\,0\le r\le t}\dlt_0(W)_a(r)<1\},\qquad
 \chi(S)=\sup_{t>0}\frac{-\log s(t)}t .\label{eq:chi}
\end{align}
The covariance matrix alone determines this constant. For one such label the constant equals $\pi^2S_{11}/8$. Here and below $\pi$ in a numerical constant is the circle constant.

A route is called critical if its mean use is zero and some circuit has strictly positive total use. The matrix $S$ describes the fluctuations of these routes only. When the current is prescribed, we repeat the tests under \eqref{q} at its chosen $t$.
\subsection{The four storage regimes}
Let $S_B(n)=\Pr(F_n)$ from the specified start, $\Lambda_B=\limsup_n S_B(n)^{1/n}$ and $L_B=\log(R/\Lambda_B)$ with infinite loss for zero factor. Thus $\Lambda_B$ is the per-step survival factor and $L_B$ measures the loss relative to unrestricted service. We first let time tend to infinity at fixed capacity. Results involving real-valued stocks use this same definition without rounding. With lattice stocks a finite killed matrix gives the factor.

\begin{thm}[Inheritance and service]\label{loc:core-start-398}\label{th:inherit}
Under H1--H4, the supremum of $\Lambda_B$ over fixed finite capacities equals the reference factor $R$ if and only if both \eqref{eq:cut} and \eqref{eq:line} hold. There are four possible regimes.
\begin{enumerate}
\item[\textup{(i)}] Failure of either test gives $\inf_B L_B>0$, even with fully loaded starts. The proof gives a finite obstruction or a spectral bound.
\item[\textup{(ii)}] If both pass and no inherited label has a positive-use circuit, $S_B(n)$ equals unrestricted service for every $n$ whenever $B$ exceeds a finite capacity threshold.
\item[\textup{(iii)}] If both pass and a critical label is present, then
\begin{equation}\label{eq:critical}
       \lim_{B\to\infty} B^2 L_B=\chi(S)\in(0,\infty).
\end{equation}
The formula permits singular covariance, arbitrary permutations, correlated withdrawals, production after use and any number of further surplus or replaceable stores.
\item[\textup{(iv)}] In the remaining case in which both tests hold, $0<\alpha<\infty$ and
\begin{equation}\label{eq:surplus}
                 \lim_{B\to\infty} B^{-1}\log L_B=-\alpha .
\end{equation}
\end{enumerate}
In (iii) for any $\delta>0$ there is $C_\delta\ge1$ independent of sufficiently large $B$ and of $n$ such that
\begin{equation}\label{eq:uniform}
 C_\delta^{-1}e^{-(\chi+\delta)n/B^2}
 \ \le\ S_B(n)R^{-n}\ \le\
 C_\delta e^{-(\chi-\delta)n/B^2}.
\end{equation}
In (iv) the corresponding rates in the two exponents are $e^{-(\alpha-\delta)B}$ on the left and $e^{-(\alpha+\delta)B}$ on the right, for $0<\delta<\alpha$. The estimates require no conditioning on an infinite history of successful service that has probability zero.
\end{thm}

\subsection{Proof of Theorem~\ref{th:inherit}}\label{sec:proofnew}
We first show why one infeasible replacement can impose a loss uniform in capacity. Inherited routes require a drift calculation. We prove the critical estimate together with the current theorem, which also treats singular covariance.
\begin{lem}[Ancestry and worst prefixes]\label{loc:core-start-424}\label{lem:port}
Inherited ports are carried bijectively on every edge. The reachable labelled chain is irreducible. A violation of \eqref{eq:cut} produces a fixed finite word that defeats every capacity. If \eqref{eq:cut} holds, replaceable ports impose no restriction at all above a fixed capacity with sufficient initial loads.
\end{lem}
\begin{proof}\label{loc:core-start-427}
Every inherited target has an inherited predecessor on each incoming edge, since otherwise it is reachable from a new load. The number of inherited ports cannot increase along an edge. Strong connectivity makes it constant. Injectivity now gives a bijection. Any path of labelled modes can be followed by a return to the initial unlabelled mode. The resulting permutation has finite order. Repeating the combined loop sufficiently many times returns the labels as well. This proves irreducibility, including periodic cases.

If a shortest distance is below a guard, a finite path from a genuine new load already has that property, using finitely many turns of a negative circuit if needed. Follow the corresponding events. In an unbounded store the last guard fails unless some earlier guard has already failed. Spillage only decreases stock. From any mode, a prefix of bounded length reaches the first mode of this word. Thus for some $m<\infty$ and $a>0$, from any start the $q$-probability of a failed word within $m$ steps is at least $a$. These constants are respectively the maximum length of the chosen words including their prefixes and the minimum product of the $q_e$ along those words. By conditioning in successive blocks and \eqref{eq:shadow}, $\Lambda_B\le R(1-a)^{1/m}$.

If the test passes, the finite shortest distances are nonnegative, $m_w\le b_{ew}$ at births and $m_w\le m_v-Y_{ev}$ on carried edges. With $B\ge\max_v m_v+2K$, starting at each $m_v$ never spills within a list and meets every guard. Larger values dominate by monotonicity. Induction at every step proves the assertion. Empty maxima in such bounds are zero.
\end{proof}

\noindent\textit{Exact stock equation.} 
For each inherited label, we measure the deficit from full stock. The initial deficit is zero. With unrestricted lower borrowing solely to locate the first failure, each elementary use $y$ gives $d\mapsto\max(0,d+y)$. Require $d\le B$ after each step. Induction gives \eqref{eq:reflect} for cumulative use including substeps, with initial deficit $x$. Interpolating the endpoint sums linearly instead changes cumulative use by at most $2K$ and reflected deficit by at most $4K$. In particular, a total use above $B$ on any interval forces failure. If every circuit has nonpositive total use, deleting circuits bounds the maximum use on every interval by $(|Z|+2)K$ with $Z$ the labelled state space. This proves part (ii) and removes the corresponding coordinates elsewhere.

\begin{lem}[Drift and dual price]\label{loc:core-start-438}\label{lem:price}
On a carried label let $\psi(t)$ be the log root in \eqref{eq:alpha}. It is analytic and convex on the real axis, $\psi(0)=0$ and $\psi'(0)=\mu_a$. A positive mean implies $\Lambda_B/R\le e^{\psi(-s)}<1$ for any sufficiently small $s>0$. Negative mean and a positive-use circuit give a unique $\alpha_a$ in \eqref{eq:alpha}, with $\psi'(\alpha_a)>0$.
\end{lem}
\begin{proof}\label{loc:core-start-441}
The irreducible tilted matrix has a simple positive Perron root, so the implicit function theorem and differentiation against the normalised left vector give analyticity and the derivative. The logarithm of the moment generating function of cumulative use $U_n$ divided by $n$ tends to $\psi$ by comparison with the positive right eigenvector. H\"older's inequality gives convexity. Service entails $U_n\le B$, so $q\{F_n\}\le C_s e^{sB+n\psi(-s)}$. Equation~\eqref{eq:shadow} transfers this bound to the original path weights. If the initial slope is negative, a repeated positive circuit forces $\psi(t)\to\infty$ as $t\to\infty$. Convexity at the first positive zero gives a strictly positive derivative there and hence uniqueness.
\end{proof}

\subsection{Surplus and the probability of a long drawdown}
For a surplus label with a positive-use circuit, let $f$ be a positive right vector at $\alpha_a$. Under the reference chain $e^{\alpha_a U_j}f(z_j)/f(z_0)$ is a mean-one martingale. Stopping at first passage over $x$ or a bounded horizon, then sending the horizon to infinity, gives a uniform bound $C e^{-\alpha_a x}$ for ever crossing from zero. Under the tilted probabilities $q_e e^{\alpha_a Y_a} f(z')/f(z)$ the ergodic mean is $\psi'(\alpha_a)>0$. For fixed $c>1/\psi'(\alpha_a)$, first passage over $B$ occurs by $\lceil c B\rceil$ with probability at least $1/2$ for all large $B$, uniformly in the finite set of starts. At passage the overshoot is at most $K$. Undoing the tilt \emph{at the stopped time} bounds the crossing probability below by $c_1 e^{-\alpha_a B}$. This is the usual exponential change of measure for ruin, applied to the labelled chain.

For a minimising label, a crossing forces failure even from full stock. Iterating blocks of length $\lceil cB\rceil$ gives the upper estimate in (iv), since $c_1e^{-\alpha B}/\lceil cB\rceil\ge e^{-(\alpha+\delta)B}$ eventually. For the converse bound, start with deficits at most $B/3$ on the fluctuating surplus labels and run
$N=\lfloor\exp((\alpha-\delta/2)B)\rfloor$ steps. Failure from the initial deficits has probability at most $C e^{-\alpha(2B/3-4K)}$. An interval starting later has probability at most $CN e^{-\alpha(B-4K)}$ by the union bound at each possible start and the stopping estimate. The constants include the finite number of labels. The probability of ending with any deficit above $B/3$ tends to zero. The initial deficit can cause this event only if total use is nonnegative, which has probability at most $C e^{-c_2N}$.

A terminal interval of length $l$ contributing more than $B/3-4K$ has probability at most $C e^{-t(B/3-4K)+l\psi(t)}$ with $\psi(t)<0$ for some $t>0$. Sum the geometric series over $l$ and labels. Thus a block restores the same inequalities with probability at least $1/2$. Requiring $\lceil n/N\rceil$ complete blocks suffices also for the last incomplete block. The negative log probability for these blocks is at most $(n/N+1)\log 2$, so rounding costs at most one extra factor of two. This proves (iv), with constants uniform in $n$ by \eqref{eq:shadow}. The same estimates show that the probability of failure on any surplus channel tends to zero over a block of length proportional to $B^2$, even when perfectly correlated with critical channels.

\subsection{How to impose a current}
A long survival time by itself need not imply frequent changes. Suppose a bounded nonnegative mark $J_e$ counts actual completed changes on edge $e$. Its stationary mean under the unweighted service law is $\mu_J=\sum_i\pi_i\sum_{e:o(e)=i}q_e J_e$. For any $r<\mu_J$ there are $C,c>0$ with
\begin{equation}\label{eq:marknew}
 \Pr(F_n,\,{\textstyle\sum} J_e\le rn)\ \le C R^n e^{-c n}
\end{equation}
under H4. Indeed, multiply each edge weight by $e^{-t(J_e-r)}$, use \eqref{eq:shadow}, and differentiate its log root at zero. The derivative $r-\mu_J$ is strictly negative. Thus too few changes are exponentially unlikely relative to service for factors close to $R$. If $\mu_J=0$, service alone gives no such inference.

We first ask whether a sufficiently large finite capacity can achieve each positive tolerance. Here the capacity may depend on the tolerance. In Section~\ref{sec:joint} we instead let the tolerance tend to zero at each fixed capacity before increasing capacity.
\begin{thm}[Supply at a prescribed current]\label{loc:core-start-461}\label{th:front}
Under H1--H4 take bounded step marks $J_e$ for physically traced changes, independent of clipping on funded paths. They may require fresh production on the actual change and a guarded return to readiness. To demand later use, incorporate a bounded tracing test into the local state or impose it separately. Let
\[
  g(t)=\log\rho\big[\textstyle\sum_{e:i\to j}p_e e^{tJ_e}\big],\qquad
  r=g'(t),\qquad t\in\R .
\]
Consider
\[
 \Gamma(r)=\lim_{\epsilon\downarrow0}\sup_{B<\infty}
      \limsup_{n\to\infty}\frac1n
       \log\Pr(F_n,\ |\textstyle\sum J_e/n-r|\le\epsilon).
\]
The unrestricted value is $g(t)-tr$. It is retained exactly when the same replacement test \eqref{eq:cut} and the inherited balances \eqref{eq:line} hold with $q$ computed from $p_e e^{tJ_e}$. For a lower threshold $\sum J_e/n\ge r-\epsilon$ this remains true for $t\ge0$. When the prescribed lower bound lies below the ordinary continuing mean, the test at zero tilt $t=0$ is necessary and sufficient.

Consider one inherited line receiving $f$ per step with net use $Y_e=W_e-f$. Assume that the other ports pass the tests at the requested rate. Assume feeding only changes the store and the bounded prefix guards, leaving the interior physics fixed. For the two-sided target, wherever $g''(t)>0$ the critical signed feed for this line satisfies
\begin{equation}\label{eq:marginal}
 f_*(r)=\E_{q(t)} W,\qquad
 \boxed{\displaystyle
 \frac{df_*}{dr}
 =\frac{\lim_{n\to\infty} n^{-1}\operatorname{Cov}_{q(t)}
               (\sum_{j=1}^n W_j,\sum_{j=1}^n J_j)}
             {\lim_{n\to\infty} n^{-1}\operatorname{Var}_{q(t)}
               (\sum_{j=1}^n J_j)}} .
\end{equation}
The derivative has units of resource per additional successful change. When ports are permuted, use the same formula on each labelled line and take their maximum for a common feed. At ties the right derivative is the largest active slope and the left derivative the smallest. A severed route can preclude the target independently of that feed.
\end{thm}
\begin{proof}\label{loc:core-start-487}
Normalise the tilted path weights using \eqref{eq:shadow}, now at root $e^{g(t)}$. Bounded weights exceeding one can be scaled by a common constant before applying Theorem~\ref{th:inherit}. The support does not change. On the specified window, removal of the factor $e^{t\sum J_e}$ costs between $e^{-n(tr+|t|\epsilon)}$ and $e^{-n(tr-|t|\epsilon)}$. For a lower threshold the latter upper bound still holds for $t\ge0$. Under the normalised chain the probability of missing the two-sided window decays exponentially for each fixed $\epsilon>0$. Apply the log-root argument of \eqref{eq:marknew} in both directions. The mean is $g'(t)$ by differentiating the eigenvalue. Consequently, if both tests pass, then for each fixed window we can choose a finite capacity whose loss lies below the positive deviation rate and is arbitrarily close to zero.

Along a subsequence attaining the limsup, the tilted mass outside the window is exponentially negligible and can be subtracted. This proves equality after removing the tilt and shrinking the window. A failed test gives a capacity-independent strict gap in that same upper bound. Without any guards the normalised mass is one, proving the unrestricted value. At a lower target below the ordinary mean the same subtraction works at zero tilt.

For the sensitivity, insert $e^{sW_e}$ as a second weight before taking the log root, and call the result $G(t,s)$. Its derivatives $G_s,G_t$ at $s=0$ give the tilted means. Apply the martingale variance calculation of Theorem~\ref{th:worknew} to each linear combination of the two marks. Orthogonality of martingale differences and the bounded endpoint correction give the stationary limiting variance per step. Polarisation therefore gives the mixed derivative as the long-run covariance. The chain rule converts the derivative with respect to the tilt to a derivative with respect to the rate by division by $G_{tt}$. The same calculation works on the labelled chain because summing over the uniquely continued labels leaves the original $J$ weights unchanged. Taking finitely many maxima proves the final assertion. This argument does not approximate the probability of an unattainable exact count by the probability of a window around it. At endpoint velocities requiring infinite tilt and at excluded support faces, use the actual path and flow tests instead.
\end{proof}

\noindent\textit{A sign that can reverse.} 
In a single mode, each service costs $c_0$ units. Let $J$ indicate that the route is rebuilt. Rebuilding costs a further $c_1$ units before service and returns $a$ units of dedicated supply afterwards. The net demand for external supply is therefore $W=c_0+(c_1-a)J$. Both values of $J$ occur with positive probability on successful steps. Then $f_*(r)=c_0+(c_1-a)r$ even though a change always costs $c_1>0$ up front. The restored supply requires its own upstream source and conversion payment. When the added production arrives only after destruction of the port that needs the next trial, the calculation must first pass \eqref{eq:cut}. This illustrates the difference between the gross cost of an action and the marginal external supply needed to preserve its rate. Persistent after-effects give the full covariance in \eqref{eq:marginal} rather than the immediate contrast.

\section{Joint cost of readiness and a prescribed current}\label{sec:joint}

At a prescribed revision rate, a withdrawal and a change of part may be the same event. A calculation based only on the variance of withdrawals then misses a constraint on the paths. We keep the two observations together and ask how their dependence changes the storage cost.
\subsection{The covariance and the readiness region}\label{sec:covariance}
We now use the law \eqref{q} at a fixed, finite, possibly vector-valued $t$. All balances and the classification of the inherited lines refer to this law. The local marks are bounded and independent of clipping. On a funded path, discarding an excess receipt does not change the mark assigned to the operation.
Put $r=\nabla g(t)$ and centred marks $H=J-r$. A critical line has zero mean use and a positive-use circuit. Let $Y$ now denote the vector of the $d$ critical uses, in units with ceiling $B$ on each line. Other fixed ratios are absorbed in the units. Suppose both tests pass. The joint covariance per period of sums of $(Y,H)$ is
\begin{equation}\label{cov}
 \Sigma=\begin{pmatrix}S&C\\ C\tr&V\end{pmatrix}
       =\E_q[M_e M_e\tr],\quad
 M_e=(Y_e,H_e)+u(j)-u(i),\quad (I-Q)u=\E_q[(Y,H)\mid i],
\end{equation}
where $S$ is the covariance of resource use per period, $V$ that of the marks and $C$ their cross-covariance. Here $i,j$ denote lifted states, $Q$ is the lifted transition matrix and the solution has zero stationary mean. The covariance includes all lags. The following fact is useful when two resources move together or a mark is completely determined by the withdrawals.

\begin{lem}[Martingale sums and the continuous limit]\label{loc:core-start-511}\label{lem:limit}
Write $A_j$ for the sum of the first $j$ vectors $(Y_e,H_e)$ on a path of lifted states $z_0,z_1,\ldots$. The martingale sum $A_j+u(z_j)-u(z_0)$ lies in $\ran\Sigma$ on every path. Divided by $B$ and interpolated at $j/B^2$, it converges in law on compact intervals to Brownian motion $(X,Z)$ with covariance $\Sigma$. Each critical use has strictly positive variance. The same assertions hold for the resource vector alone with covariance $S$.
\end{lem}
\begin{proof}\label{loc:core-start-514}
Irreducibility gives a unique centred solution in \eqref{cov}. The increments $M_e$ are bounded martingale differences. A null vector annihilates each increment by positivity of the stationary edge masses. In a zero-variance coordinate, cumulative use is a difference of bounded potentials, precluding a positive circuit. Conversely, if a centred coordinate has no positive circuit, a negative circuit could be subtracted with a small positive coefficient from the stationary flow. Decomposing the remainder would then give a positive circuit. Thus every circuit has total zero and path integration gives a potential.

The predictable covariance divided by $B^2$ up to step $\lfloor B^2s\rfloor$ converges to $s\Sigma$ by the finite-chain ergodic theorem. Boundedness and a finite time mesh give uniform convergence on compact intervals. Scaled jumps vanish uniformly. The martingale functional central limit theorem \citep{probMartingale} applies even with periodicity. The finite set of starts gives uniform lower limits on open sets and convergence on continuity sets. Bounded endpoint and ordering errors vanish on this scale.
\end{proof}
Sums along $\ker V$ telescope to bounded endpoint differences. Dividing by $n$ and then shrinking the tolerance therefore lets us remove these directions, even if the remaining mark space has dimension zero.

\noindent\textit{Readiness geometry.} 
Let $x$ be the initial deficit in capacity units and $X(s)$ the cumulative net use up to scaled time $s$. Excess receipts spill at full stock. The cumulative spill $L_x$ keeps the deficit $\dlt_x(X)$ nonnegative, coordinate by coordinate, according to
\[
  \dlt_x(X)(s)=x+X(s)+L_x(s),\qquad
  L_x(s)=\max\{0,-\inf_{v\le s}(x+X(v))\}.
\]
The same formula at ordered substeps gives the discrete deficit from full, until failure. A compact, convex, downward closed $G\subseteq[0,1]^d$ contains $[0,\gamma]^d$ for some $\gamma>0$. Downward closed means that smaller nonnegative deficits are also accepted. Throughout the history, we test whether the actual deficit divided by $B$ lies in $G$. The acceptance region may lie between $(1-\delta_B)G$ and $(1+\delta_B)G$, where $\delta_B\to0$. The stock constraints still apply. This includes fixed prefix charges and \eqref{hall} with strict slack. The test is in carried coordinates. If routing changes the test, a single invariant $G$ must be verified or derived. An average over different thresholds does not justify using a single region. Other lines retain their own solvency tests. Denote the joint service and readiness event by $F_{n,G}$.

\subsection{The joint theorem}
Write $H_l$ for the centred mark of the $l$th operation. Let $z$ be a real vector in the remaining mark space.
The rate $\Gamma_{B,G}(r)$ measures survival at the specified current. The rate $P_G(z)$ weights the limiting Brownian paths by their terminal marks over a time horizon $T$ on the Brownian scale.
\begin{align}
 \Gamma_{B,G}(r)&=\lim_{\epsilon\downarrow0}\limsup_{n\to\infty}
 n^{-1}\log\Pr\{F_{n,G},\ \|\textstyle\sum_{l=1}^n H_l\|_\infty\le n\epsilon\},\label{rate}\\
 P_G(z)&=\lim_{T\to\infty}T^{-1}\log
 \E\left[e^{z\tr Z(T)}\,\one\{\dlt_0(X)(s)\in G,\ 0\le s\le T\}\right].\label{press}
\end{align}
The limits in \eqref{rate} are taken at \emph{each fixed capacity}. Tightening the current only after increasing capacity answers a different question. Let $\psi_G(m)$ be the negative log survival rate of $\dlt_0(X+ms)$ in $G$ for $m$ in the range of $S$. The rate exists by monotonicity in the starting deficit, the Markov property and submultiplicativity. Keeping the Brownian path in a small ball on its linear support, with returns to a smaller ball in each unit interval, gives a finite rate even with this drift. Gaussian translation yields
\[
 P_G(z)=\tfrac12 z\tr Vz-\psi_G(Cz).
\]

\begin{thm}[Joint cost of continuous readiness and a prescribed current]\label{loc:core-start-545}\label{main}
Assume H1--H4, both feasibility tests at $t$, and the covariance and readiness conditions above. If there is a critical line, then, even for singular $\Sigma$,
\begin{equation}\label{law}
 \boxed{\lim_{B\to\infty} B^2\{g(t)-t\tr r-\Gamma_{B,G}(r)\}
 =\law(G,\Sigma):=\sup_{z}\{\psi_G(Cz)-\tfrac12 z\tr Vz\}.}
\end{equation}
The same holds for the lower time limit. The coefficient is strictly positive and finite. For $b>0$, $\law(bG,\Sigma)=b^{-2}\law(G,\Sigma)$ in the corresponding scaled domain. The extra leading cost of retaining a specified option at this same current is $\law(G,\Sigma)-\law([0,1]^d,\Sigma)\ge0$. This comparison keeps the physical reference and all ongoing payments fixed.
\end{thm}

The optimisation in \eqref{law} can require prices of arbitrarily large magnitude. This matters in the opening example, where the covariance is singular. We first bound the probability from above. We then identify the combinations of stores that must lose essentially no stock to spills and construct paths attaining the bound.

\subsection{An upper bound on survival}\label{block-upper}
For fixed $T,z$, split the path into blocks of $N=\lfloor TB^2\rfloor$ steps. Remove the tilt $t$ via \eqref{q} and insert $\exp(z\tr\sum H/B)$. The log price error per step is at most $(\|t\|_1+\|z\|_1/B)\epsilon$, plus a bounded log endpoint term divided by $n$. On each block, first enlarge the actual acceptance set to $(1+\delta_B)G$ and drop the other solvency tests for this upper bound. Reflection preserves the order of starting deficits. Since the enlarged set is downward closed, resetting the critical deficits to zero preserves every accepted path and leaves its mark weight unchanged. This argument needs no monotonicity of the intermediate acceptance set. Interpolating endpoint sums instead of ordered packets changes the scaled deficits by $O(B^{-1})$, since the reflection map is Lipschitz. The closed-set bound in the joint functional limit gives at most the expectation in \eqref{press} for the limiting upper block mass. Exponentials are uniformly integrable by the bounded martingale differences in \eqref{cov}, also at $2z$. Convexity covers the interpolated checkpoints, and the enlargement vanishes as $B\to\infty$.

Multiply the block suprema, allowing a bounded final factor at fixed $B,T$. Take $n\to\infty$, then $\epsilon\downarrow0$, then $B\to\infty$, then $T\to\infty$. The lower limit of the loss coefficient is therefore at least $-P_G(z)$ for each $z$. The bound $-P_G(0)$ is positive since at least one component can exceed its ceiling in unit time. Brownian scaling gives $P_{bG}(z)=b^{-2}P_G(bz)$.

\noindent\textit{Substitutions.} Lemma~\ref{lem:softlimit} below extends this argument to alternatives that lose a fixed fraction of conditional mass and respect a bound on the amount they can add to each critical reserve. The lower bound uses the original operations.

\subsection{Which lines must behave as if they cannot spill?}
Write $\calW=\ran\Sigma\subseteq\R^d\times\R^k$ for the support of the joint increments, with $k$ retained mark directions. Set
\[
 E=\{x:(x,0)\in\calW\},\qquad
 I=\bigcup_{w\in E^\perp,\ w\ge0}\supp w,\qquad F=I^c .
\]
By summation we can choose one such $w$ that is positive on all of $I$. If $I$ is empty, take the zero vector. There is an $h$ with $w\tr x=h\tr v$ for every $(x,v)\in\calW$, by factoring through $v$. At zero average centred current, a positive weighted amount of spill on these lines cannot be sustained indefinitely. Other lines can collectively be refilled at zero centred current in the following precise sense.

\begin{lem}[Available displacements]\label{loc:core-start-571}\label{linear}
There is a $u\in E$ with $u_I=0$ and $u_F<0$ if $F$ is nonempty. Let $N_0$ be the space of mark directions $\xi$ for which $\xi\tr v$ equals some linear functional of $x_I$ on $\calW$. Write $U=N_0^\perp$ and $Z_U=\pr_U Z$. For any $v\in U$ one can realise $(x,v)\in\calW$ with $x_I=0$ and $x_F$ as negative as desired. For unit $v$ and a fixed negative target bound, such displacements can be uniformly bounded.
\end{lem}
\begin{proof}\label{loc:core-start-574}
Otherwise, separation of the projected subspace $\{x_F:x\in E,x_I=0\}$ from the open negative orthant gives a nonzero nonnegative annihilator on $F$. Its functional on $E$ factors through $x_I$. Add suitable $I$ coefficients to annihilate $E$, then add a large multiple of $w$ to make all coefficients nonnegative. This contradicts the definition of $I$. The image in mark space of $\{(x,v)\in\calW:x_I=0\}$ has annihilator exactly $N_0$, hence is $U$. Take a linear right inverse on the image and add a multiple of $(u,0)$. Empty groups impose no conditions.
\end{proof}

For $z\in U$ let
\[
 a_T^G(y,z)=\E\!\left[e^{z\tr Z_U(T)}\one\{(y+X_I(s),\dlt_0(X_F)(s))\in G
                   ,\ 0\le s\le T\}\right].
\]
Set $A_T^G(z)=\sup_{(y,0)\in G}a_T^G(y,z)$.
Here the $I$ coordinates run without reflection between their two walls. In particular, they must stay nonnegative. Put $p_G(z)=\lim_{T\to\infty}T^{-1}\log A_T^G(z)$. This limit is the infimum by submultiplicativity, since restarting $F$ at zero can only increase survival. Confinement in a small ball of the support with an interior $I$ start gives an exponential lower bound. On a compact set of initial states the supremum is attained by upper semicontinuity for the closed path event. We use the fact that Brownian motion on its linear support has positive probability to stay within any fixed open tube about a linear chord in that support. This follows from Gaussian endpoints and the Brownian bridge small-ball property, or subdivision into sufficiently short intervals. A compact family of chords has a uniform lower bound by a finite cover.

\begin{lem}[Removing the forced reflections]\label{loc:core-start-586}\label{force}
\[
  \inf_{\zeta\in\R^k}P_G(\zeta)=\inf_{z\in U}p_G(z)>-\infty.
\]
\end{lem}
\begin{proof}\label{loc:core-start-591}
On the confined event, $X_I(T)$ is bounded. The $N_0$ component of the mark in the exponential therefore costs at most a constant at fixed price. Reflection from zero gives deficits no larger than the nonnegative unreflected paths. Thus $P_G(\zeta)\ge p_G(\pr_U\zeta)$.

For the reverse inequality, choose $z\in U$ and tilt by $z+a h$, $a>0$. Along reflected paths started at zero, $h\tr Z(T)=w\tr(\dlt_0(X)(T)-L_0(T))$. On survival the endpoint contributes at most $e^{a\max_{x\in G}w\tr x}$ once over the entire history. Split into intervals of length $T$ with multiplicative penalty $e^{-a w\tr\Delta L}$. Bound each interval by its supremum over reflected starts in $G$. On letting $a\to\infty$ at fixed $T$, that supremum decreases to $A_T^G(z)$. To see this, choose convergent subsequences of maximising starts. The regulators and paths depend continuously on the start. The reverse Fatou lemma, applied with the integrable Gaussian weight, bounds the limit by the contribution from surviving paths in the closed region with zero $I$ regulator. These are precisely the confined $I$ paths, and setting the $F$ start to zero helps. The reverse bound follows by retaining just those paths. This argument also applies if $h=0$. Hence $\inf_\zeta P_G(\zeta)\le T^{-1}\log A_T^G(z)$. Send $T$ to infinity.

To prove finiteness, choose an interior $I$ start and small margins. For a unit direction $v\in U$ use Lemma~\ref{linear} on each unit interval to move the marks by $v$, holding $I$ fixed and driving $F$ down. At the next interval correct the small $I$ error by a bounded linear lifting of its negative in $\pr_I\calW$ to $\calW$. The mark error of the correction is bounded by a constant times that starting error. A sufficiently small fixed tube keeps $I$ in the interior, returns $F$ near zero and yields $v\tr\Delta Z_U\ge1/2$. Compactness gives a common probability $c>0$ per interval. Thus $p_G(z)\ge |z|/2+\log c$ for $z\ne0$, using integer times. The same bound at zero with a possibly smaller $c$ follows by a small tube. When $U=\{0\}$ only the latter is needed.
\end{proof}

\subsection{A common starting position for the remaining tilts}
In a singular system the starting points with the best survival under different tilts could lie in different invariant slices. Allowing a free change of slice between blocks would overstate what the system can do. Convexity of the readiness region resolves this issue.

Fix $0<b<b'<1$. Choose a small $\delta>0$. Translate every possible $I$ start of $bG$ by $\delta\one_I$ and call the resulting compact convex set $Y$. Choose $\delta$ small enough that the translated paths and all starts have additional upper margin in $b'G$. Indeed $bG+[0,(b'-b)\gamma]^d\subset b'G$ by convexity. For fixed $T$ the function $\log a_T^{b'G}(y,z)$ on $Y\times U$ is finite, upper semicontinuous and concave in $y$, and continuous and convex in $z$. Finiteness follows from interior slack and the tube construction. For concavity, reflection on $F$ at a fixed time is the supremum of linear increments including zero. The joint constraint in path and starting point is convex by downward closure and convexity of $G$. Impose it first on a finite mesh using mesh minima. Gaussian integration on its support preserves log concavity by Prékopa's theorem \citep{citePrekopa}, also with a linear tilt. As the nested meshes become dense, the admissible events decrease to the continuous constraint. This proves concavity. Upper semicontinuity and price continuity follow by domination on each bounded price set.

Sion's minimax theorem \citep{probMinimax} gives a single $y=y_T\in Y$ for which
\begin{align}
 \inf_{z\in U}\log a_T^{b'G}(y,z)
 &=\inf_{z\in U}\max_{\tilde y\in Y}\log a_T^{b'G}(\tilde y,z)
 \ \ge\ \inf_{z\in U}\log A_T^{bG}(z) \notag\\
 &\ge T\inf_{z\in U}p_{bG}(z)=-T\law(G,\Sigma)/b^2 .\label{minim}
\end{align}
The last step uses Lemma~\ref{force} and scaling. For all $y\in Y$ the unit tube proof of that lemma works with the same margins in $b'G$. For integer $T$ it gives $\log a_T^{b'G}(y,z)\ge T(|z|/2-C_b)$ with a constant depending on the chosen margins. The bound keeps the remaining minimising prices in a bounded set.

\subsection{A lower bound that carries the stocks across blocks}\label{lower}
At fixed $B$, the construction must allow us to concatenate arbitrarily many blocks, even when a linear combination of the marks forces zero average spill.

\noindent\textit{Interior path and return.} 
Translate the nominal $I$ start $y$ once more by a small positive vector $\delta'\one_I$, obtaining $y_*$. Every nominal path in \eqref{minim} now has lower margin $\delta'$ on $I$ and uniform upper slack in $G$. Choose the margins inside a fixed smaller dilation of $G$, contained in $(1-\delta_B)G$ for all large $B$. Choose $e>0$ much smaller than both margins. Use the cumulative martingale displacements from \eqref{cov} in units of $B$. Track an \emph{unreflected} fictitious $I$ position, initially $y_*$, using the same initial state for the potential difference throughout. At the start of each block it differs from $y_*$ by less than $e$ in $\pr_I\calW$. Actual reflected $F$ deficits start below $e$. On the main part of length $\lfloor TB^2\rfloor$ approximate the nominal paths by an open enlargement smaller than the margins, using reflection from zero on $F$.

This enlargement can be taken as an open neighbourhood of the entire nominal path event in the uniform topology. Start errors and bounded prefix corrections fit in the margins. The fictitious $I$ process without the potential term stays positive and dominates the true deficits started full. The $F$ path error is bounded by the initial $e$ plus a vanishing uniform correction. The actual endpoint therefore has fixed upper slack. Using a fictitious position only discards resources in the proof.

Allow a further $\lfloor B^2\rfloor$ steps to return. Write the current fictitious $I$ position, including the potential difference, as $x$. Lift $y_*-x\in\pr_I\calW$ by a fixed linear right inverse. Add a bounded multiple of $(u,0)$ from Lemma~\ref{linear} so every $F$ displacement is less than $-2$. Use an open tube around the resulting unit chord. On $I$ the nominal path is linear between interior points. On $F$ its reflection lies below the interpolation from the current deficit to zero. Convexity and downward closure keep the chord inside with slack. A sufficiently fine tube returns $I$ within $e$ in its allowed subspace, $F$ below $e$, and bounds the residual mark displacement by a uniform $C$. Its probability is bounded below by $c_e>0$ uniformly by the finite tube cover and the joint functional limit. The telescoping error on $I$ uses the same initial reference throughout. No errors accumulate at joins.

Let $d$ be a carried deficit and $u(i)$ its potential at a boundary, and write $v$ for the corresponding nominal position in scaled units. If $|u|$ and the absolute prefix discrepancies are bounded by $K$, the inequality $d+u(i)\le Bv+2K$ is preserved at the next boundary on the forced lines. Indeed the new deficit is the maximum of the old deficit plus the complete net use and each suffix use. In the first term the potentials telescope. Each suffix starts at an operation boundary up to an error of at most $K$, and the nominal position there is nonnegative. At intermediate checks the additional prefix and potential errors are at most $3K$. For a reflected line use the corresponding nominal reflected upper bound, since the reflected endpoint dominates every nominal suffix. At a join the free lines use the actual small deficit. Thus even a sequence of checks within each operation needs only $O(K/B)$ slack, independent of the number of blocks.

\noindent\textit{Surplus and replaceable lines.} 
For a carried line with negative mean, its log moment root $\psi(s)$ has negative derivative at zero, so $\psi(s)<0$ for some $s>0$. Exponential Markov bounds with the positive eigenvector give $\Pr\{\sum_{j=1}^l Y_j>x\}\le C_s e^{-sx+l\psi(s)}$ uniformly in modes. From an initial deficit of at most $B/3$ the probability of failure over $O(TB^2)$ steps or of ending above $B/3$ is $o(1)$ for fixed $T$, by summing over intervals for failure and terminal suffixes for the endpoint. For the contribution from the entire block, it suffices to bound the probability of nonnegative total use, which decays exponentially in the block length. Bounded ordering errors affect only the constants. Subtracting the exceptional probability requires no independence. For tilted weights on compact sets, we apply Cauchy--Schwarz and the exponential moment bound. Replaceable lines and lines without a positive circuit remain feasible on concatenations by the shortest-distance and circuit bounds of Section~\ref{sec:data}.

\noindent\textit{Centring the remaining marks.} 
Let $K_{B,s}(z)$ be the log $q$-mass of this repeatable block from any permitted start $s$, weighted by $e^{z\tr\sum H_U/B}$, with $H_U=\pr_U H$. On every compact price set,
\begin{equation}\label{join}
 K_{B,s}(z)\ge \log a_T^{b'G}(y,z)+\log c_e-C|z|-o(1),
\end{equation}
uniformly for fixed $T$. To prove the bound, apply the open-set lower limit to the enlarged main event and continuous positive weight, using truncation if needed. Condition on its endpoint for the return bound. Subtract the surplus exceptions. If uniformity failed, we could pass to a subsequence on which the prices converge and the initial mode is constant. The same open event works for every allowed offset. The nominal weighted probability is positive and continuous on the compact price set. This proves \eqref{join}.

One can also arrange for a favourable price on the return itself. The lift fixing the $I$ offset has a bounded projected mark. By Lemma~\ref{linear}, add a displacement at zero $I$ with projected mark chosen to bring the total projected mark to $z/|z|$ when $z\ne0$, or to zero otherwise. Then add the drain on $F$. The choices stay in a compact set of slopes. Include all the corresponding open return tubes in the event, shrinking their radii uniformly so the price gain on the tube chosen for $z$ is at least $|z|/2$. Integrating over the entire union gives this gain in the lower bound in place of $-C|z|$. This variant keeps the event independent of price. Integer rounding can be made once for the combined duration $T+1$ since a discrepancy of one step is absorbed by the same strict margins.

Choose a fixed radius $R_0$ with $R_0/2>C_b+1$. For large integer $T$ and then large $B$, \eqref{join} is positive on the sphere and $K_{B,s}(0)\le0$. If $U$ is nontrivial, convexity gives an interior minimiser $z_s$ with gradient zero. If $U$ is trivial, use zero. At fixed length the block restrictions can be chosen by measurable tube tests and involve only finitely many possible subsets of words. Choose a minimiser for each such subset. By \eqref{minim} the minimum is at least
\[
 -T\law(G,\Sigma)/b^2+\log c_e-C R_0-o(1).
\]
For the proof, we change measure to the normalised tilted distribution restricted to the admissible blocks. Its residual mark total has zero conditional mean at each block, as does its inner product with $z_s/B$. Both are bounded at fixed $B,T$. For $k$ blocks the expected squared norm of either sum is at most $kD$ for a fixed $D=D(B,T)$, since every cross term vanishes after conditioning on the past. Both sums are then bounded by $k\eta$ except on mass at most $2D/(k\eta^2)$. The missing $N_0$ component is a linear function of the \emph{cumulative} displacement on $I$ including the Poisson potential difference up to a bounded endpoint error. It automatically has vanishing time average. Undoing the block tilts thus costs at most the negative of the stated minimum per block, plus $\eta$ per block on a set whose probability under the new measure tends to one. For each fixed empirical tolerance choose $\eta$ sufficiently small and then take $k$ large. The same argument works with the potential-adjusted projected mark in the tilt, because the potential differences telescope when recovering the unweighted total mark, and the price-weighted sum is separately centred. A final complete block followed by restriction to the requested prefix handles arbitrary lengths, since the partial mark error is bounded at fixed block length. The change of measure requires neither physical sampling of blocks nor a reset of the system.

Remove the first tilt as in the upper bound. After taking the time and tolerance limits, take $B$ large, then $T$ large, and finally $b\uparrow1$. This gives the opposite inequality in \eqref{law}, including the lower time limit, and proves Theorem~\ref{main}. A terminal assay uniformly bounded below on these lower histories or a fixed paid access prefix reaching such starts changes no rate, provided the same upper bound holds. At each $B$ such a prefix must have positive mass and bounded duration and mark contribution independent of the requested horizon. A terminal test that forbids these histories requires a separate lower argument.

\subsection{Completion of the critical case of Theorem~\ref{th:inherit}}
Take $t=0$, no marks, and $G=[0,1]^d$. The covariance in \eqref{law} reduces to $S$, the pressure at zero equals $-\chi(S)$ and $\Gamma_{B,G}=\log\Lambda_B$. In Lemma~\ref{force} the space $E$ is now $\ran S$. Thus the coordinates supported by a nonnegative vector in its orthogonal complement can be confined without reflection at the same exponential rate. This also follows directly by bounding their total weighted spill, as shown in Lemma~\ref{d:lem:confine}.
Starting from full stock, a block of $\lfloor TB^2\rfloor$ steps has limiting upper success probability under $q$ at most $s(T)$ for the critical coordinates.

Reflection is Lipschitz for the uniform norm, and hitting the ceiling without exceeding it before $T$ has probability zero. Indeed, each nonzero coordinate immediately crosses upwards after a first hit strictly before $T$, and its reflected endpoint has the law of the absolute value of a one-dimensional centred Gaussian by reflection. A union over coordinates suffices. Starting with less stock only lowers survival. Choose $T$ with $-\log s(T)/T>\chi-\delta/2$. Iterating complete blocks proves the upper inequality in \eqref{eq:uniform} after allowing for the remainder and the bounded vector ratio.

For the lower bound in \eqref{eq:uniform}, take $b$ close enough to one, then an integer $T$ large enough in \eqref{join}. With no prices, each block of length $N=\lfloor TB^2\rfloor+\lfloor B^2\rfloor$ returns to the allowed starts with conditional mass at least $c_e\exp\{-T\chi(S)/b^2-o(1)\}$. Its negative logarithm divided by $N$ is at most $(\chi(S)+\delta)/B^2$ for all large $B$. Require $\lceil n/N\rceil$ complete blocks. The last costs a bounded factor independent of $B,n$. The endpoint ratio in \eqref{eq:shadow} is bounded too.
For a single fluctuating coordinate, reflected Brownian motion has the same law as the absolute value of Brownian motion. Its transition density is the zero-flux heat kernel on the half-line. Killing the process at one leaves the Neumann condition at zero and imposes a Dirichlet condition at one. The eigenfunctions $\cos((j+1/2)\pi x)$ have decay rates $S_{11}(j+1/2)^2\pi^2/2$. The expansion of the constant initial function one in these eigenfunctions has a positive first coefficient and a summable exponentially damped tail at every positive time. This gives $\chi=\pi^2S_{11}/8$. Together the preceding arguments prove Theorem~\ref{th:inherit}.

\subsection{What rejected deposits predict}\label{sec:spill}
Can we detect the cost of a prescribed current before restricting the sample to histories that meet it? Consider a battery that often reaches full charge. A surplus arriving at that moment goes to waste. If this waste persists at a positive rate, sustained service requires average withdrawals below average receipts. If each withdrawal triggers a change of part, the surviving histories can therefore contain fewer changes. For several correlated stores, the test depends on how rejected deposits are distributed among them.

Keep the law $q$ of \eqref{q} and the tests of Theorem~\ref{main}. Use every history that passes $F_{n,G}$, before imposing any tolerance on the empirical current. Write $U_n$ for the vector of cumulative amounts rejected by the critical stores, following each label and counting the excess at every deposit within a step. Define the residual covariance $K$ and the additional coefficient $\Delta$ by
\[
 K=V-C\tr S^+C,\qquad
 \Delta=\law(G,\Sigma)-\psi_G(0)=P_G(0)-\inf_z P_G(z).
\]
Here and below the superscript $+$ on a symmetric covariance denotes its inverse on its range and zero on its kernel. The baseline $\psi_G(0)$ measures service and readiness under the same $q$. When $t\ne0$, one can generate this law directly or weight the original trajectories by the likelihood ratio in \eqref{q}. Simply retaining survivors of the original law can give a different population.

\begin{thm}[Detecting the cost of a current from service and readiness]\label{loc:core-start-664}\label{th:spill}
There is a nonnegative vector $s\in\ran S$ such that, setting $b=C\tr S^+s$, the two conditional measurements
\begin{equation}\label{eq:spill}
  \frac{B}{n}U_n,\qquad \frac{B}{n}\sum_{\ell=1}^n H_\ell
  \quad\text{have respective centres}\quad s,\ -b .
\end{equation}
For each $\delta>0$, there is $k>0$ such that the conditional probability of an error of at least $\delta$ in any spill coordinate or in the Euclidean norm of the mark vector is at most $\exp(-kn/B^2)$. This holds uniformly over initial modes with full stock, for every sufficiently large $B$ and then all sufficiently large $n$ depending on $B$. The conditioning mass is positive there. Both conditional means converge in the same order, in the sense that their errors eventually fall below every positive tolerance. Furthermore,
\begin{equation}\label{eq:detect}
 \boxed{\Delta=0\ \Longleftrightarrow\ b=0},\qquad
 \Delta\ge \tfrac12 b\tr V^+ b,\qquad
 \Delta\le\tfrac12 b\tr K^+ b\quad\text{if } b\in\ran K .
\end{equation}
Thus one can test for zero extra cost either from the shift in the mean mark or from the projected mean spill. The size of the spill alone cannot decide the question.
\end{thm}

\begin{proof}\label{loc:core-start-679}
\emph{The conditional drift of the driver.}
Write $W=(X,Z)$ for the limiting Brownian motion, $A_T$ for survival of the reflected uses through $T$ in $G$, and $g$ locally for a real linear functional of $W$. Put
\[
 p_T(g)=T^{-1}\log\E[e^{g(W(T))}\one_{A_T}],\quad
 Q(g)=\tfrac12\E[g(W(1))^2],\quad
 m_T(g)=T^{-1}\E[g(W(T))\mid A_T].
\]
The same drift translation and submultiplicativity as in \eqref{press} give a finite limit $p(g)$ of $p_T(g)$. In particular $p(z\tr Z)=P_G(z)$, where the argument denotes the functional selecting and pricing the mark. We claim
\begin{equation}\label{eq:squeeze}
 m_T(g)\le p_T(g)-p_T(0)\le m_T(g)+Q(g).
\end{equation}
The first inequality is Jensen's inequality under survival. For the second, $p_T-Q$ is concave. Indeed the exponential change of law translates the resource path by the linear drift $\E[X(1)g(W(1))]$. Under this translation the deficit at a fixed time is the coordinatewise maximum of affine increments from earlier times, including zero and the increment from the start. Convexity and downward closure of $G$ make every finite collection of these tests a convex restriction on the Gaussian coordinates and the price together. Even for a singular law, the finite vector of observations is a linear image of independent Gaussian variables. Integration preserves log concavity \citep{citePrekopa}. Refine the time sets along nested grids dense in $[0,T]$. The tests decrease to $A_T$ by continuity and closedness. Positive survival allows passage to logarithms. Now write zero as the convex combination of $g,-ug$ with weights $u/(1+u),1/(1+u)$ for $u>0$. Concavity and the first inequality at $-ug$ bound the increment at $g$ by $m_T(g)+(1+u)Q(g)$. Send $u$ to zero.

For $u>0$ the secant $[p_T(ug)-p_T(0)]/u$ lies between $m_T(g)$ and $m_T(g)+uQ(g)$. At fixed $u$ it converges as $T$ grows. Since $u$ can be arbitrarily small, $m_T(g)$ is Cauchy. Its limit $m(g)$ is linear, and \eqref{eq:squeeze} holds for $p,m$ in place of $p_T,m_T$. This avoids differentiating a limit of eigenvalues.

\emph{Projection and cost.}
Set $s_i=-m(X_i)$. On survival, adding the nonnegative regulator to $X_i(T)$ gives a number in $[0,1]$. Consequently $s_i$ is the limit of the conditional mean regulator divided by $T$. A price producing zero resource drift satisfies $p(ug)=p(0)+u^2Q(g)$, so its linear response vanishes. Applying this to resource prices in $\ker S$ shows that $s\in\ran S$.

For a mark price $z$, take $y=S^+Cz$. Every vector annihilated by $S$ also annihilates $C$ on the left, by zero variance, so $Sy=Cz$. The residual $z\tr Z-y\tr X$ has zero resource drift and variance $z\tr Kz$ at time one. The two prices therefore give the same translated survival probability and their pressures differ by $z\tr Kz/2$. Their linear responses coincide at $-s\tr y=-b\tr z$. In particular $b$ annihilates $\ker V$. The lower inequality of \eqref{eq:squeeze} at the resource price and the upper one at the mark price now give
\[
 \tfrac12 z\tr Kz\le P_G(z)-P_G(0)+b\tr z\le \tfrac12 z\tr Vz .
\]
Taking $z=V^+b$ gives the lower bound on $\Delta$. Completing the square with $K^+ b$ gives the upper bound when $b\in\ran K$. Positivity on the range of $V$ and the choice $b=0$ prove the equivalence, including singular residuals. The infimum need not be attained.

\emph{Concentration on the discrete histories.}
Let $A_n$ now be the sum of the discrete observations $(Y,H)$ as in Lemma~\ref{lem:limit}. For each $a>p(g)$ and real $c$, the argument of Section~\ref{block-upper} gives
\[
 q\{F_{n,G},\ Bg(A_n)/n\ge c\}\le\exp\{n(a-c)/B^2\}
\]
eventually in $B$ and then in $n$. In detail, choose $T$ so that the logarithm of the limiting weighted block mass per unit time is strictly below $a$. The closed relaxed test and bounded exponential second moments then give a bound $\exp(a'\lfloor TB^2\rfloor/B^2)$ per block for some $a'<a$. The incomplete block has bounded weight at fixed $B,T$, and the potential correction telescopes once over the whole word. On the required event removing the price costs at most $\exp(-nc/B^2)$. The margin $a-a'$ absorbs both remaining factors. There is no separate current constraint on individual blocks.

The lower bound with no mark gives $q(F_{n,G})\ge\exp(nv/B^2)$ eventually for any $v<p(0)$. For an upward error $\delta$ choose $u>0$ with $uQ(g)<\delta$. Then $p(ug)-u(m(g)+\delta)<p(0)$. Use the last two estimates with price $ug$ and threshold $u(m(g)+\delta)$, choosing the exponents strictly within this gap. Dividing by the survival probability gives exponential decay. Apply the same argument to $-g$ and take a finite union for the resource coordinates and an orthonormal basis of the mark space. A coordinate tolerance below $\delta/(1+\dim\ran V)$ suffices for the mark norm. A slight decrease in the exponent absorbs the size of the union.

Finally, at a substep with signed debit $a$ and deficit $x$, the new deficit is $\max(0,x+a)$ and the rejected receipt is $\max(0,-x-a)$. Summation from full stock gives terminal deficit equal to total net use plus $U_n$. The terminal contribution in \eqref{eq:spill} is at most $2B^2/n$ per coordinate by the outer comparison for large $B$. Reducing the error tolerance before taking $n$ large proves the joint assertion. At fixed $B$ the scaled observations have a bound $K_B$ independent of $n$, by the bounded alphabet and this identity. The error of a conditional mean with centre $z$ is at most $\delta+(K_B+\|z\|)\exp(-kn/B^2)$. Taking $\delta$ small and then using the ordered bounds proves the mean assertions. Two distinct centres cannot both satisfy the concentration estimate, since the open balls of radius half their distance are disjoint.
\end{proof}

The comparison in \eqref{eq:detect} keeps the readiness requirement fixed and adds a prescribed current. In contrast, the last comparison in Theorem~\ref{main} keeps the current fixed and adds a readiness requirement. These are different experimental interventions. Section~\ref{sec:trace} gives a second measurement for independent resource coordinates, based on time spent near full stock.
\section{One critical reserve}\label{sec:robin}
The single-store case makes the coefficient explicit. Take $G=[0,1]$ and write $\Gamma_B(r)=\Gamma_{B,G}(r)$. The inherited balance and replacement tests pass at the prescribed tilt, and all other lines are replaceable, have bounded drawdown or have strict surplus. With $C=c\tr$, let $\sigma^2$ denote the variance of the sole critical use. The joint covariance matrix and the fraction $\rho^2$ of that variance explained by the marks are
\begin{equation}\label{eq:covcurrent}
 \begin{pmatrix}\sigma^2&c^{\mathsf T}\\c&V\end{pmatrix},\qquad
 \rho^2=\frac{c^{\mathsf T} V^{-1}c}{\sigma^2}\in[0,1].
\end{equation}
Work on the range of $V$. A null direction sums to a bounded potential difference and is automatically within any positive tolerance for sufficiently large $n$. If no nonzero direction remains, set $\rho^2=0$. Thus $\rho^2$ is the fraction of variance of resource use accounted for by its best linear prediction from the required currents on this time scale. It includes all cross-lags. If the interior word law stays fixed, changing the constant battery feed shifts the mean use without changing its variance.

For a real $b$ let $\lambda(b)$ be the lowest eigenvalue of $-u''$ on $[0,1]$ with $u'(0)=b u(0)$ and $u(1)=0$. For $b\ge0$, $\lambda(b)=k^2$ with $-k\cot k=b$, $\pi/2\le k<\pi$. Define
\begin{equation}\label{eq:robin}
 {\cal K}(\rho^2)=
 \begin{cases}
  \pi^2/4,&\rho^2=0,\\
  \displaystyle\sup_{b\ge0}\left\{\lambda(b)-(\rho^{-2}-1)b^2\right\},&0<\rho^2\le1 .
 \end{cases}
\end{equation}

\begin{thm}[Current constraint in an interval]\label{loc:core-start-734}\label{th:current}
Under the preceding conditions and H1--H4,
\begin{equation}\label{eq:current}
 \boxed{\displaystyle
 \lim_{B\to\infty} B^2\left[g(t)-t^{\mathsf T} r-\Gamma_B(r)\right]
       = \frac{\sigma^2}{2}\,{\cal K}(\rho^2).}
\end{equation}
The cost rises strictly from $\pi^2\sigma^2/8$ to $\pi^2\sigma^2/2$ as the explained fraction goes from zero to one. For a single mark with $c\ge0$ and $t\ge0$ the same conclusion holds if the only requirement is a frequency of at least $r-\epsilon$. These limits also hold with the lower limit in time in \eqref{rate}. A paid fixed entry prefix reaching the required start, and a terminal test with uniform positive probability on the lower events, do not change the result.

The formula continues to hold over adaptive, strictly costly alternatives under the bounded changes specified in Lemma~\ref{lem:softlimit} below, using the reference operation when it is funded. The cost is relative to the reference rate with the requested current. Local laws determine all quantities on the right. In particular, at the ordinary current corresponding to $t=0$, the benchmark is simply $\log R$.
\end{thm}
\begin{lem}[The one-dimensional boundary calculation]\label{loc:core-start-745}\label{lem:robin}
For scalar $X$ and any $z$, let $m=c^{\mathsf T} z$. The large-$T$ log rate of the expectation in \eqref{press} for $G=[0,1]$ is
\begin{equation}\label{eq:brownrate}
 \tfrac12 z^{\mathsf T} V z-\psi_1(m),\qquad
 \psi_w(m)=\frac{m^2}{2\sigma^2}+
     \frac{\sigma^2}{2w^2}\lambda(mw/\sigma^2).
\end{equation}
For width $w>0$ the same rate with $\psi_w$ holds from any fixed interior reflected start, also requiring an endpoint in any fixed nonempty open subinterval of $(0,w)$.
\end{lem}
\begin{proof}\label{loc:core-start-754}
Completing squares in independent Gaussian time increments shows that exponential weighting by $Z(T)$ multiplies total mass by $\exp(T z^{\mathsf T} V z/2)$ and adds drift $m$ to $X$. Representing the increments in their range gives the same conclusion for singular joint covariance. Cylinder events generate the Borel sets of the continuous path space. Reflection therefore gives the diffusion with generator $\sigma^2\partial_{xx}/2+m\partial_x$ with a Neumann condition at zero and killing at $w$. Indeed the regulator in \eqref{eq:reflect} increases only at zero, so its term in the stopped It\^o formula vanishes for this boundary condition. Applying the formula to the backward solution until exit identifies the killed transition with the heat evolution under these boundary conditions. Approximation under the heat kernel extends the argument to indicators of bounded intervals.

Substituting $f(x)=e^{-mx/\sigma^2}u(x/w)$ in the backward equation gives the stated two-point problem and decay rates \eqref{eq:brownrate}. The quadratic form for $-u''$ is $\int_0^1|u'|^2+b|u(0)|^2$ on $u(1)=0$, divided by $\int_0^1|u|^2$ for the Rayleigh quotient. The trace bound $|u(0)|^2\le2\|u\|_2\|u'\|_2$ gives a lower bound. After a shift by a sufficiently large constant, the inverse is compact and self-adjoint by the one-dimensional compact embedding. The spectral theorem gives the separated expansion. Taking the absolute value of a first eigenfunction preserves the quadratic form. Uniqueness for the second-order equation at a zero minimum then gives strict positivity on $[0,1)$.

The eigenvalues are simple by the endpoint data. Explicit positive-frequency functions are $\sin(k(1-x))$ with $-k\cot k=b$. There is at most one nonpositive eigenvalue. Its eigenfunction is $1-x$ at $b=-1$ or $\sinh(k(1-x))$ with $-k\coth k=b$ for $b<-1$. At high frequencies the eigenfrequencies grow linearly in their index and the normalised eigenfunctions are uniformly bounded. Thus the series and its needed derivatives converge at positive times, and the leading coefficient is positive for both terminal tests. This proves the rate and shows that the terminal distribution has no atoms in the interior. The spectral method and reflected boundary problems themselves are established techniques \citep{probReflected,probLocal}.
\end{proof}

\begin{figure}[htbp]
\centering
\includegraphics[width=.81\linewidth]{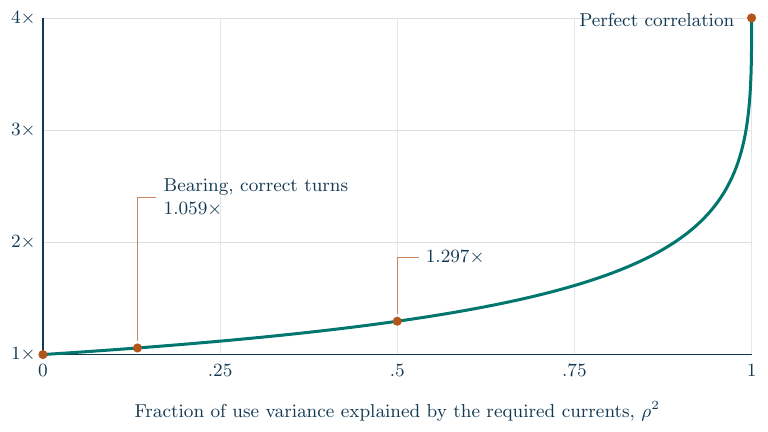}
\caption{Ratio of the critical log loss to its value without a current constraint, $4{\cal K}(\rho^2)/\pi^2$. The ratio applies to one reserve. It neither measures work nor bounds the corresponding ratio for a joint region.}\label{fig:curve}
\end{figure}

\begin{proof}[Proof of Theorem~\ref{th:current}]\label{loc:core-start-762}
Theorem~\ref{main} gives the two-sided result with coefficient
\begin{equation}\label{eq:robinopt}
 \sup_{z}\{\psi_1(c^{\mathsf T} z)- z^{\mathsf T} V z/2\}.
\end{equation}
For the scalar lower-frequency request the same calculation works with $t,z\ge0$, using only the lower edge of the window.

If $c=0$ set $z=0$. Otherwise the minimum of $z^{\mathsf T}Vz$ subject to $c^{\mathsf T} z=m$ is $m^2/(c^{\mathsf T} V^{-1}c)$ by Cauchy--Schwarz, attained with $z$ proportional to $V^{-1}c$. Set $b=m/\sigma^2$. The form in Lemma~\ref{lem:robin} is increasing in $b$, so negative $b$ cannot improve the maximum. This gives \eqref{eq:robin} times $\sigma^2/2$, using only $z\ge0$ in the scalar case with $c\ge0$. At zero the derivative of $\lambda$ is two by the sine equation, and $\lambda(b)\uparrow\pi^2$ as $b\to\infty$. For $0<\rho^2<1$ the maximum is attained at a strictly positive finite $b$. Increasing $\rho^2$ strictly improves its value there. At one the supremum is $\pi^2$. At zero the right limit is $\lambda(0)$ since the maximising $b$ must tend to zero. This proves the stated range.

A two-sided window supplies the opposite bound also for a lower threshold. Replacing the width one by $a>0$ divides the coefficient by $a^2$ by Brownian scaling. Lemma~\ref{lem:softlimit} gives the asserted extension, since its upper bound and the available reference paths give the same coefficient.
\end{proof}
Figure~\ref{fig:curve} shows how much the current can cost even when its target is the ordinary mean. The largest multiplier corresponds to an exactly predictable use. For this endpoint the optimal tilt can escape to infinity. Independent interval calculations in Sections~\ref{singlecheck} and~\ref{d:sec:robincheck} treat both perfect and imperfect prediction.

\section{How reliable must a future sequence be?}\label{sec:future}
We have so far specified the acceptable deficits directly. A reliability target gives a physical way to choose them. At each inspection we ask how likely the system would be to complete a specified sequence of changes from its present stock. The actual history remains undisturbed.

\noindent\textit{The two clocks.} 
The first clock measures ordinary service while the system maintains its apparatus without changing its operating rule. The second clock starts only on a challenge, which requires $h_B=\lfloor\tau B^2\rfloor$ consecutive changes, $\tau>0$, without commissioning from outside. This scale is where fluctuations of order $\sqrt{h_B}$ first compete with a store of order $B$ under zero mean use. Other horizons are considered below. We evaluate the physical response probability at \emph{each} quiet checkpoint. The hypothetical trials overlap, so multiplying their probabilities would give the wrong quantity.

Consider a device with $B+1$ slots for active assay components. A challenge mandates a change of operative bearer with two possible layouts, one of which passes the trial. The incumbent maintains support while the system builds a candidate. An informative assay consumes one active component at a specified cost. Once the tested role transfers, only the installed successor can turn fresh feed into new active components before the next deadline. Each installed bearer must also reassemble and arm the testing fixture using a separate paid stroke. A stocked but disarmed fixture fails. The last component may be spent while the assay remains in progress.

A committed transfer with no component left after processing cannot begin another trial. Require at least one component at every completed return. No other route makes a component after that loss. Prepared feed, rejection of waste and timing for up to two products are charged. In the ideal test all other operations succeed deterministically when funded. Let the successor, in addition to rearming, produce two active components with probability $p$ and zero otherwise, independently. Retained components are usable on later trials. If a separate test requires evidence of fresh production on \emph{every} trial, then zero production fails that different test. Here restoration concerns usable apparatus with its inherited stock, and actual successor production can be traced.

\begin{figure}[htbp]
\centering
\includegraphics[width=\linewidth]{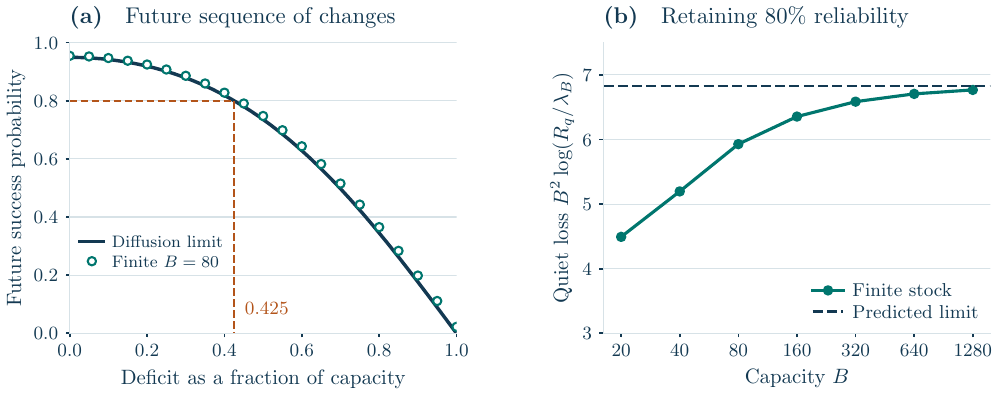}
\caption{Two separate timescales in Theorem~\ref{future}. In (a) the finite probe uses 1,280 consecutive changes with $B=80$. The dashed lines show the limiting inverse threshold at $\theta=0.8$. In (b) the vertical scale is $B^2\log(R_q/\lambda_B)$ for the quiet process with $h_B=B^2/5$. Each point uses the largest passing integer deficit and the actual finite root. The dashed line is $6.82912$ from \eqref{retained}. Both variances are one. Both curves are deterministic.}
\label{fig:clocks}
\end{figure}

The assay stock has deficit $j=B+1-s$ when $s$ components are active. Its increment is $Y=1$ with probability $1-p$ and $-1$ with probability $p$. Spillage reflects the deficit at zero, and failure occurs at $B+1$. Even the last step must leave enough stock to begin another trial. A separate quiet law can spend components in maintenance and replenish them without making an operative change. For example, while a component remains, a unit debit and a unit receipt may occur independently, each with probability $1/2$ per step. The difference of these two indicators has variance $1/2$. For the unit variance in Figure~\ref{fig:clocks}, the quiet law instead chooses either a unit debit or a unit receipt with equal probabilities, independently across steps. Its ordinary service can continue after the assay becomes impossible. Test equipment already carried by the system remains charged throughout. This construction couples the two clocks through a real inherited stock.

\begin{thm}[From future reliability to the price of unused capacity]\label{loc:core-start-792}\label{future}
Assume the probe uses bounded ordered increments on a finite irreducible stochastic mode chain, no other failures on funded paths, uniform full access to the same carried line and unchanged transition probabilities up to shortage. Let $\mu_f$ be its stationary mean use. Let the quiet reference be as in Section~\ref{sec:data} with that sole critical line of variance $\sigma_q^2>0$, other tests passed, and no required current. Its unrestricted service root is $R_q$. Require actual probe success probability at least $\theta\in(0,1)$ at every quiet checkpoint. Write $\lambda_B(\theta,\tau)$ for the resulting quiet service factor.
\begin{enumerate}
\item[\textup{(i)}] If $\mu_f>0$, no state passes for large $B$. If $\mu_f<0$, every state with any fixed positive fraction of the store remaining passes for large $B$. In the second case the leading quiet loss is unchanged, $B^2\log(R_q/\lambda_B)\to\pi^2\sigma_q^2/8$.
\item[\textup{(ii)}] If $\mu_f=0$ and the probe has long-run variance $\sigma_f^2>0$, set $k_j=(j+\tfrac12)\pi$ and
\begin{equation}\label{futureheat}
 u(\tau,x)=\sum_{j=0}^\infty \frac{2(-1)^j}{k_j}
  e^{-\sigma_f^2 k_j^2\tau/2}\cos(k_j x),\qquad \theta_* = u(\tau,0).
\end{equation}
For $0<\theta<\theta_*$ there is a unique $a\in(0,1)$ with $u(\tau,a)=\theta$. The required stock fraction tends to $1-a$ and
\begin{equation}\label{retained}
 \boxed{\lim_{B\to\infty} B^2\log\frac{R_q}{\lambda_B(\theta,\tau)}
      = \frac{\pi^2\sigma_q^2}{8a^2}.}
\end{equation}
For $\theta>\theta_*$ all states fail for large $B$. At equality the scaled loss diverges even if some finite sizes still pass.
\item[\textup{(iii)}] Approaching the limiting reliability ceiling from below gives the quantitative boundary law
\begin{equation}\label{pole}
 \lim_{\theta\uparrow\theta_*}(\theta_*-\theta)
     \lim_{B\to\infty} B^2\log\frac{R_q}{\lambda_B(\theta,\tau)}
 =\frac{\pi^2\sigma_q^2}{8\sigma_f^2}\,[-\partial_\tau u(\tau,0)] .
\end{equation}
\end{enumerate}
The same independently computed width $a$ can be inserted as a line constraint in Theorem~\ref{main} when the operating process also has required currents and further critical reserves.
\end{thm}
\begin{proof}\label{loc:core-start-816}
A positive mean exhausts even full stock on the probe time scale by the ergodic theorem. For negative mean, the exponential bound on positive excursions from Section~\ref{lower} summed over $O(B^2)$ start times gives uniform failure probability tending to zero above any fixed positive stock fraction. Squeeze the quiet test between widths $1-\eta$ and $1$, then send $\eta$ to zero.

At criticality the functional limit from \eqref{cov} and reflection give the probe survival probability in a unit interval started at normalised deficit $x$, with reflection at zero and absorption at one. Ordered prefixes and a fixed terminal stock margin change the normalised threshold by $O(1/B)$. Hitting without crossing before $\tau$ has probability zero by the strong Markov property, and a hit exactly at $\tau$ has zero probability by the continuous reflected endpoint density. For an initial deficit of one, the limiting survival probability is zero by immediate upward crossing. Convergence holds along every convergent sequence of starts, hence uniformly over the compact interval and finitely many modes.

The heat equation with Neumann condition at zero, Dirichlet condition at one and initial value one gives \eqref{futureheat} by cosine expansion. The solution is strictly decreasing in $x$ for $0<x<1$ by monotonicity and the strong maximum principle applied to its spatial derivative, with strictly negative derivative at the absorbing end. It is strictly decreasing in time with $\partial_\tau u(\tau,0)<0$ by the same principle applied to the time derivative after even reflection at zero. Positivity, nonconstant time dependence and monotonicity exclude an identically zero derivative on an earlier time interval.

Consequently the finite test contains every normalised deficit up to $a-\eta$ and excludes every one beyond $a+\eta$ for large $B$, uniformly in the initial modes. This remains true if equal stocks can have different success probabilities at finite $B$. Theorem~\ref{main}, with no marks, and the interval eigenvalue at zero drift give \eqref{retained} by squeezing. At $\theta=\theta_*$ the admissible width is at most every $\eta>0$ eventually. The same upper probability bound gives divergence. Finally the Neumann derivative vanishes at zero and the heat equation gives $\theta_*-\theta=-\partial_\tau u(\tau,0)a^2/\sigma_f^2+o(a^2)$. This proves \eqref{pole}.
\end{proof}

\noindent\textit{A matched intervention on internal reconstruction.} 
In the fair two-product example, disable the successor's production contact during the probe and dissipate the same stroke budget in an inert load. Leave the existing stock, the old support, input stream, candidate fabrication and every quiet operation unchanged. A single change from at least two active components still succeeds. The test with $h_B>B$ now fails from \emph{every} initial fill, because it consumes one component each time without replacement and must return at least one. With the intact contact it passes above the derived stock floor when $\theta<\theta_*$. Supplying the same processed products through an independently powered replacement contact restores the original curve if it reproduces the full conditional timing, charges and product law. This last control checks functional restoration separately from the internal provenance requirement. Holding the charge fixed isolates the effect of the processed products and shows why the installed maker is necessary within the declared boundary. They do not distinguish internal and external origins by their common availability curve.

\begin{cor}[A joint readiness region calculated from several future reserves]\label{loc:core-start-829}\label{multi}
Let the probe instead have several critical carried lines with centred bounded uses and Brownian covariance $S_f$. The matrix may be singular, but every diagonal entry is positive. Take the same fixed normalised coordinates as in the operating process, and the same future duration $\lfloor\tau B^2\rfloor$. With no other failures on funded paths define
\[
 u_f(x)=\Pr\{\dlt_x(X_f)(s)\in[0,1]^d,\ 0\le s\le\tau\},
 \qquad G_\theta=\{x\in[0,1]^d:u_f(x)\ge\theta\},
\]
where $X_f$ is Brownian with covariance $S_f$. For $0<\theta<u_f(0)$ the actual repeated reliability test has coefficient $\law(G_\theta,\Sigma)$ under Theorem~\ref{main}. The probe and operating covariances need not agree. For a finite family of separately required protocols, intersect their regions, assuming strict slack at zero for each.
\end{cor}
\begin{proof}\label{loc:core-start-837}
Uniform convergence follows by the same joint functional limit and a union over coordinate boundary hits. Positivity at zero follows by a small tube. The probability is continuous by the zero boundary probability argument and monotone in each starting deficit. It vanishes on the upper faces. Reflection at a fixed time in each coordinate is a maximum of affine functions in the start and the driving path. Gaussian integration on nested meshes as in the proof of Theorem~\ref{main} gives log concavity in $x$. Consequently $G_\theta$ is compact, downward closed and convex with an inner cube. For each $\eta\in(0,1)$, the smaller set $(1-\eta)G_\theta$ has uniform slack by
$u_f((1-\eta)x)\ge u_f(0)^\eta u_f(x)^{1-\eta}$. On the complement of the relative interior of $(1+\eta)G_\theta$ in the unit box, the continuous function is bounded strictly below $\theta$ by compactness, since every point of $G_\theta$ has relative upper slack in that dilation. These two inclusions transfer to the true finite tests. Apply Theorem~\ref{main} and let $\eta\downarrow0$. For intersections the same dilations work simultaneously.
\end{proof}
We can therefore combine two processes that can be measured independently. Probe dynamics determine the states where the apparatus could still deliver a future sequence. Actual operating dynamics determine the cost of never leaving that set while meeting the required current. Reducing either process to its mean discards information needed by the other.

In the fair two-product example $\mu_f=1-2p$ and $\sigma_f^2=1$ at $p=1/2$. If $\tau=0.2$ and $\sigma_q^2=1$, the maximal limiting probe reliability is approximately $0.949305$. Requiring $0.8$ leaves usable width $0.425033$ and requires about $57.50\%$ of stock. These are predictions from the future experiment before measuring any long quiet run. A second device producing the same components by an external route has the same response up to the loss boundary if matched there. If it can restart at zero within the probe deadline, the boundary condition must be retested.

At zero mean, \eqref{cov} decomposes cumulative use into a bounded endpoint difference and a martingale with second moment $O(h_B)$. Running drawdown is at most twice the maximum absolute cumulative use plus a bounded within-step term. For $h_B=o(B^2)$ the maximal inequality therefore gives reliability tending to one from every fixed positive stock fraction. For $h_B/B^2\to\infty$, reliability from such stocks tends to zero exactly when the long-run variance is positive. Indeed, the functional limit gives a common positive lower bound on exhaustion in $\lfloor B^2\rfloor$ steps even from full stock. Conditional multiplication over successive blocks proves decay. At zero variance the martingale increments vanish, so bounded stock suffices at every horizon. Alternating one withdrawal with one receipt is an example. A separate unavoidable conditional failure probability $\eta>0$ per change bounds success by $(1-\eta)^{h_B}$, regardless of fuel. In that case the unconditional probability of success tends to zero as the probe length grows. For a finite target sequence use the actual product \eqref{oneprobe} with $c=A^{h_B}\one$. Conditioning away these failures would change the question.

Figure~\ref{fig:clocks} separates the finite probability of completing the test from the long-run cost of remaining able to pass it. The finite cost changes in steps as the last acceptable integer deficit moves.

\noindent\textit{A general form of the boundary prediction.} 
If a different independently measured decreasing limiting probe response satisfies $u(0)-u(x)\sim Kx^\nu$ with $K,\nu>0$, the same squeeze gives a quiet coefficient asymptotic to $(\pi^2\sigma_q^2/8)(K/(u(0)-\theta))^{2/\nu}$. Uniform probe convergence and an isolated inverse threshold are required. The simple pole in \eqref{pole} is tied to reflection at a full store. It is a test of the boundary physics.
\section{Predictions that distinguish resource couplings}\label{sec:pred}

The cost of imposing a revision rate depends on how changes coincide with flows into and out of each store. For independent resource coordinates, a second measurement complements the rejected deposits of Theorem~\ref{th:spill}. We use the two designs in the introduction to calculate how this dependence affects the cost.
\subsection{Which resource measurements predict an extra cost?}\label{sec:trace}
Before imposing a frequency constraint, measure how often each reserve approaches \emph{full} capacity along histories of long service. These measurements can reveal whether the constraint adds to the leading cost. Full stores matter because the next incoming material can be lost. Assume independent Brownian resource coordinates $S=\diag(\sigma_i^2)>0$. The marks can be arbitrarily correlated with these coordinates and with each other. The region $G$ can couple the coordinates, as in Corollary~\ref{multi}. Define
\[
 K=V-C\tr S^{-1}C,\quad
 E(f)=\tfrac12\sum_i\sigma_i^2\int_G|\partial_i f|^2\,dx,\quad
 T_i(f)=\int_{G\cap\{x_i=0\}} f^2\,dS_i .
\]
Here $K$ is the residual mark covariance after linear regression on the resource uses, $E(f)$ measures the weighted squared gradient of $f$, $T_i(f)$ integrates $f^2$ against surface measure $dS_i$ on the full face (a point value in dimension one), and $K^+$ denotes the Moore--Penrose inverse. Let $\mathcal H$ consist of nonnegative $L^2$-unit functions on $G$ whose extension by zero to the rest of the nonnegative orthant belongs to $H^1$ there. Thus they vanish on the exit boundary and can be nonzero at the reflecting faces. Denote the unique minimiser of $E$ on $\mathcal H$ by $f_0$.
\par\Needspace{6\baselineskip}
\begin{thm}[Boundary measurements and the exact cost]\label{loc:core-start-869}\label{trace}
Set $v(f)=C\tr T(f)$. The coefficient of Theorem~\ref{main} satisfies
\begin{equation}\label{tracecost}
 \boxed{\law(G,\Sigma)=
 \min_{\substack{f\in\mathcal H\\v(f)\in\ran K}}
       \left\{ E(f)+\tfrac18 v(f)\tr K^+v(f)\right\}.}
\end{equation}
Requiring the current adds zero leading cost if and only if $C\tr T(f_0)=0$. The baseline is the confinement cost without the current constraint under the \emph{same} reference tilt. In particular at $t=0$ the comparison uses the ordinary operating law. In the limiting diffusion, for a uniform initial deficit in $G$ and exit time $\zeta$,
\begin{equation}\label{observe}
 T_i(f_0)=\lim_{\epsilon\downarrow0}\epsilon^{-1}
    \lim_{T\to\infty}
    \Pr\{(\dlt_{x}(X)(T/2))_i<\epsilon\mid \zeta>T\}.
\end{equation}
Thus no current-conditioned measurement is needed for this zero-cost test.
\end{thm}
\begin{proof}\label{loc:core-start-884}
\emph{The operator on the joint region.}

With constant drift $m$ the reflected diffusion is symmetric for the density $w(x)=e^{2m\tr S^{-1}x}$. Its killed rate is the minimum of $\tfrac12\int_G\sum_i\sigma_i^2|\partial_i u|^2 w$ at $\int_G u^2 w=1$ with zero extension as above. We justify this assertion for a possibly nonsmooth convex $G$.

Enclose $G$ in the reflecting box $[0,2]^d$. The product of the one-dimensional Neumann evolutions has this energy on the full box by integration by parts and the product eigenbasis. Add the bounded killing potential $M\one_{G^c}$ to the positive operator. Its semigroup weights paths by the exponential of minus the integrated potential, as follows also by expanding the exponential in ordered time integrals and applying the Markov property. As $M\to\infty$ the weight decreases to the event of staying in $G$, since a continuous path entering its open complement spends positive time there. A first hit of the upper boundary before terminal time exits immediately with probability one. A supporting hyperplane there has an outward nonnegative normal by downward closure in the orthant. The projection of fresh Brownian increments onto it has positive variance, the drift is bounded and the lower regulators can only increase the projection. The terminal boundary has zero probability by absolute continuity. The auxiliary outer wall is never reached on survival.

For the energy limit, the resolvent at $1$ minimises the penalised energy plus the weighted squared norm minus twice the weighted inner product with the input. Minimisers have bounded $H^1$ norm and mass outside $G$ at most $O(M^{-1})$. Compactness in $L^2$ and weak lower semicontinuity identify the unique limit by testing against every competitor vanishing outside $G$. Hence the resolvents converge strongly to the restricted resolvent extended by zero. The same holds for the semigroups at time $s>0$ by uniform polynomial approximation to $r\mapsto e^{-s(1/r-1)}$ on $[0,1]$ with value zero at zero. This identifies the killed energy. Compactness gives a first eigenfunction. Strict positivity of the interior heat transition between open subsets of this connected convex domain follows by interior tubes, or by comparison along a finite chain of overlapping interior balls. The first nonnegative eigenfunction is unique up to normalisation by positivity improvement. Equivalently, two linearly independent first eigenfunctions would yield a sign-changing first eigenfunction whose positive and negative parts separately minimise, contrary to interior positivity.

The rate from full stock equals the first eigenvalue. By monotonicity, survival from full stock is at least the average for an initial density proportional to $w$, which has positive ground-state projection. For the upper bound apply one unit of smoothing to the remaining survival function. Its value from zero is bounded by a constant times the latter's weighted $L^2$ norm. To obtain this bound, remove the constant drift over the first unit of time by the Gaussian likelihood ratio and apply Cauchy--Schwarz. At zero drift the product of the reflected Gaussian endpoint densities is bounded. The spectral norm supplies the remaining exponential decay.

\noindent\textit{Removing the price.} 
Substitute $u=e^{-m\tr S^{-1}x}f$ in the energy. The cross term is $\tfrac12\sum_i m_i T_i(f)$ by integration over the box with the zero extension. Consequently \eqref{law} equals
\[
 \sup_z\inf_{f\in\mathcal H}
 \left\{E(f)+\tfrac12 z\tr C\tr T(f)-\tfrac12 z\tr K z\right\}.
\]
The mixed Robin terms also appear in transforms of boundary local times \citep{probMulti}. To interchange these operations use densities $p=f^2$. The set of densities is convex. The gradient energy is convex in $p$, since taking the Euclidean norm of $(\sqrt{\alpha}f,\sqrt{1-\alpha}\,g)$ contracts the sum of squared gradients. Traces of the squares mix linearly. For fixed $z$ the functional is lower semicontinuous in $L^1$ of densities. Indeed a sequence with bounded values has bounded energy by the trace inequality
$T_i(f)\le2\|f\|_2\|\partial_i f\|_2$, obtained by integration from the face to the far side of the box. Convergence of densities implies $L^2$ convergence of their square roots. The same inequality on differences then gives convergence of traces, and weak lower semicontinuity handles the energy.

Use Sion's theorem first on a closed price ball. As its radius increases, the minimised suprema increase and are bounded above by the energy of any smooth interior unit function with zero face traces. Evaluating at zero price gives a uniform energy bound on the minimisers. Extracting a subsequence that converges strongly in $L^2$ and testing at each fixed price gives the full minimax equality and proves attainment. Maximisation of the quadratic gives infinity unless $v(f)\in\ran K$, and otherwise gives exactly the penalty in \eqref{tracecost}. It vanishes on that range only at zero. Uniqueness of $f_0$ proves the equivalence.

\noindent\textit{Measurement.} 
At zero drift, symmetry implies that the midpoint density of the surviving diffusion from a uniform start is proportional to the square of the survival probability over half the interval. Its normalised limit is $f_0^2$ by the simple leading eigenvalue. Averaging $f_0^2$ in a strip of width $\epsilon$ normal to the coordinate face gives $T_i(f_0)$ in the limit by the $H^1$ trace in that coordinate. This proves \eqref{observe}.
\end{proof}
For direct approximation of \eqref{observe} by the operating process, the diffusion limit at fixed $T,\epsilon$ comes first. Then send $T$ to infinity and finally decrease the strip width. The functional limit justifies the first step for the normalised reference experiment with uniform prepared deficits. An observed long-history sample at a fixed small capacity need not yet give this value. The criterion is not expected to remain a diagonal surface formula when $S$ has off-diagonal entries and the reflection is normal in the original axes. Theorem~\ref{main} still applies in that case.

\subsection{When the prescribed current adds no leading cost}
Suppose $S=\diag(\sigma_i^2)$ and $G=\prod_i[0,a_i]$. The resource Brownian coordinates are independent, though they can share the same marks. Translation by a price leaves their covariance unchanged, so $\psi_G(Cz)=\sum_i\psi_{[0,a_i]}((Cz)_i)$ with each line's variance. By \eqref{eq:brownrate} the derivative of the $i$th term at zero drift is $1/a_i$. Since $P_G$ is convex as a limit of normalised log moment functions,
\begin{equation}\label{zero}
 \boxed{
 \law(G,\Sigma)=\sum_i\frac{\pi^2\sigma_i^2}{8a_i^2}
 \quad\Longleftrightarrow\quad C\tr(1/a_i)_i=0.}
\end{equation}
Indeed, zero must minimise $P_G$, equivalently its gradient vanishes. This tests the \emph{additional} leading price of fixing the actual current at its tilted mean. Individual correlations need not vanish. Varying only an unused rebuilding requirement can break a cancellation.

\noindent\textit{Equal predictability, different costs.} 
Take two independent fair $\pm1$ uses and unit widths. Consider the counts $J_+=1+(Y_1+Y_2)/2$ and $J_-=1+(Y_1-Y_2)/2$. A physical realisation has two slots. In the first design a debit on either line marks an actual change. In the second, a change on line two delivers a receipt after a separately funded operation, whereas the alternative consumes a packet. Mark only an actual role transfer in each slot. Both counts have the same distribution, variance and perfect linear predictability from the flows. With $J_+$ the centred mark fixes the sum and the minimal coefficient is $\pi^2$, by \eqref{eq:brownrate} at positive prices tending to infinity on both lines. With $J_-$ the price derivative cancels and the coefficient is $\pi^2/4$ by \eqref{zero}. A scalar measure of predictability loses the sign and orientation relative to the boundaries. If we change just one of the widths, \eqref{zero} predicts a strict additional cost even for $J_-$. This tests a different restriction from the single-line multiplier.

\subsection{A shared rebuilding requirement gives a fivefold cost}\label{sec:tri}
We return to the two stores of the introduction. They rule out extending the fourfold ceiling of Theorem~\ref{th:current} to several critical lines. Prepare two stores with $B$ packets each. Quiet operating access is separate. At each step select one of the two, then independently spend or receive one packet there, with all four outcomes equally likely. Count one operative change on a debit, so $2J-1=Y_1+Y_2$. In addition to ordinary solvency, require readiness for a future, independently tested reconstruction needing $B$ packets in total. Both stores connect to the successor's rebuilding inlet during that test. By \eqref{hall}, normalised deficits must satisfy $x_1+x_2\le1$. This is pooling \emph{during the future test}. Pooling the ordinary stocks before every actual debit would describe a different process.

In the second design of the introduction an auxiliary actuator pays for the second station to make a change and return one packet while steady service consumes one. Both designs have the same auxiliary supply and account for unused energy. Only the local reserves enter the following comparison.

\begin{thm}[Exact triangle comparison]\label{loc:core-start-928}\label{tri}
For integer $B\ge1$ let $r_B^\triangle$ denote the factor for continuous readiness and $d_B^\triangle$ that with $\overline J\to1/2$ in the order \eqref{rate}. Then
\begin{align}
 r_B^\triangle&=\cos^2\!\frac{\pi}{2(B+2)},&
 d_B^\triangle&=\tfrac12\left(\cos\frac{\pi}{B+3}+\cos\frac{2\pi}{B+3}\right),\label{triangle}\\
 -\lim_{B\to\infty} B^2\log r_B^\triangle&=\pi^2/4,&
 -\lim_{B\to\infty} B^2\log d_B^\triangle&=5\pi^2/4.\notag
\end{align}
With the equally frequent alternative change mark $2J'-1=Y_1-Y_2$, requiring its mean adds zero exponential cost at every $B$.
\end{thm}
\begin{proof}\label{loc:core-start-938}
Use integer deficits $(i,j)$ with $i,j\ge0,\ i+j\le B$. A negative step at a zero coordinate leaves the state unchanged. A step crossing the diagonal is killed. With $k=\pi/(2(B+2))$, the function
\[
 f(i,j)=\cos(k(i+j+1))\cos(k(i-j))
\]
is strictly positive in this set, zero at $i+j=B+1$ and unchanged on replacing $i=0$ by $-1$ or $j=0$ by $-1$ at the corresponding wall. Averaging the four neighbours gives $\cos^2(k) f$ by the cosine addition formula. This proves the first root.

Total unreflected use equals end deficit sum minus the number of holding steps. The centred mark thus forces holding frequency to zero at fixed $B$. In the finite flow formula every maximising feasible flow has zero weight on all holds. Conversely every flow on the graph without holds has centred mean zero because the sum telescopes. That graph is connected in both directions. Set $u=\pi/(B+3)$. A positive eigenfunction without holds is
\[
 h(i,j)=\sin(u(i+1))\sin(u(j+1))\big[\cos(u(i+1))+\cos(u(j+1))\big].
\]
It vanishes at $i=-1$, $j=-1$ and $i+j=B+1$. The sum of cosines is positive inside by the half-angle formula. Expand a sine times a cosine into a double-frequency sine. Averaging neighbours now gives the second root in \eqref{triangle}. Taylor expansion gives the displayed limits, since $-\log x$ lies between $1-x$ and $(1-x)/x$ for $0<x\le1$. For $J'$ the original maximising stationary flow is symmetric under exchange of coordinates, so the centred mean is already zero.

A direct counting argument explains why the order of limits matters for the two current constraints. Write $r=r_B^\triangle$, $d=d_B^\triangle$, and test the signed counts $2J-1$ and $2J'-1$ in a band of half-width $ne$ around zero. Write $S$ for the number of holds. For the first mark the sum equals $i_n+j_n-S$. Once $ne\ge B$, every surviving path without holds passes. Every passing path has $S\le B+ne$. Weight each hold by $q$, with $0<q\le1$. At most two of the four offers can hold, so the resulting operator applied to $h$ is at most $(d+q/2)h$. Bounding $h$ above and below by positive constants on the finite triangle and iterating gives, for the probability $P$ of passing and surviving,
\[
 c\,d^n \le P\le C\,q^{-(B+ne)}(d+q/2)^n.
\]
Here and below $c,C$ can depend on $B$. Set $q=e\le1$. After dividing the logarithms by $n$ and taking the time limits, we find that the difference between the bounds is at most $\log(1+e/(2d))-e\log e$, which tends to zero.

For $J'$, partition the surviving words of length $m$ by signed count. Some class contains at least $c(4r)^m/(2m+1)$ words by the bounds on $f$. Join any ordered pair from this class using $B$ pairs of alternating deposits and exchange the two stations in the second word. The deposits are real offers, restore both stocks and contribute zero signed count. Exchange negates the second count. One final deposit handles odd lengths. The cuts are fixed, so the input pair is recovered uniquely. For $n=2m+2B$ or $2m+2B+1$ and $ne\ge1$, the squared class size divided by $4^n$ is a lower bound. Its log rate is $\log r$, matching the unrestricted upper bound at every fixed $e>0$.
\end{proof}
\noindent\textit{Why the two modes differ.}
Set $L=B+2$, $x=i+1$ and $y=L-j$. The triangle becomes $1\le x<y\le L$. For two one-dimensional modes $v,w$, the determinant $v(x)w(y)-v(y)w(x)$ vanishes at collision. Its multiplier is the average of their multipliers because only one coordinate moves at a time. With holding, take $\cos(\pi(x-1/2)/L)$ and the constant one. With killing at the outer sites take $\sin(2\pi x/(L+1))$ and $\sin(\pi x/(L+1))$. The respective wall values agree across the boundary or vanish there. The determinants are positive by strict decrease of cosine on $(0,\pi)$, in the second case after factoring out the positive sines. These pairs give $r,d$ directly. Killing a spill is used only for the auxiliary operator.

For real capacities and a pooled requirement of the same size, the deficits from full remain integral. All payment and pooled tests therefore use $\lfloor B\rfloor$ in the exact factors. This leaves both limiting constants unchanged. The equivalence of the two input mark laws also has a specific scope. Interchanging deposit and debit at the second station preserves the uniform law of words, but can change survival. At capacity one the origin can hold in two ways or move to either neighbour. Each neighbour can return or hold. Thus twelve two-step words survive. Sorting them by zero, one and two changes gives counts $(4,8,0)$ for $J$ and $(3,6,3)$ for $J'$.

The same constants are the two familiar mixed and Dirichlet triangle eigenvalues with the present diffusion normalisation \citep{probReflectTriangle,probTriangle,citeTrianglemix}. Our calculation identifies which boundary condition the \emph{current of actual changes} imposes for a specified future reconstruction test. With the same four packet increments, the same test and exactly the same one-step distribution of change counts, changing that coupling takes the factor from five to one. The calculation leaves open the largest possible factor.

\noindent\textit{Independent check of the boundary measurement.} 
In the limiting triangle the free normalised eigenfunction is $f_0(x,y)=\sqrt2(\cos(\pi x)+\cos(\pi y))$. Its squared norm is one by reflecting the triangle into the unit square. Both $T_i(f_0)$ equal $2\int_0^1(1+\cos(\pi y))^2\,dy=3$. For $J$ the two entries of $C$ are $1/4,1/4$, giving $C\tr T=3/2$. Here $K=0$, so \eqref{tracecost} forces both boundary traces to vanish. For $J'$ the entries are $1/4,-1/4$, giving zero at the same $f_0$. This recovers the choice of boundary conditions from the unconstrained surviving histories. On a box the ground state is a product of normalised cosines, each spanning a quarter period. The resulting trace is $T_i(f_0)=2/a_i$, which recovers~\eqref{zero}.

\subsection{A causal contrast at equal total readiness cost}\label{sec:causal}
Return to the two independent streams of fair $\pm1$ uses. A debit on line one now counts as one actual change, so $J=(1+Y_1)/2$. Present service requires both stocks to be solvent. Independently define a future challenge to rebuild an assay unit, with timing and individual trace as in Section~\ref{sec:what}. Its successor must activate $m$ paid parallel sites before the next deadline. Each consumes one packet through a common manifold. All other steps, including the predecessor's support through testing, are funded and identical. The sites cannot be left unfinished, nor can the next trial start without their output. With one inlet connected to line $i$ and no bypass, \eqref{hall} gives exactly $s_i\ge m$. Switch the inlet to the other line at identical cost. No such probe is actually executed during the retention measurement. The installed routing, verified by separate interventions, changes which states would allow a successful future trial. To make the whole trial internal, power the manifold from the successor's own activation path. An external device with the identical inlet constraint gives the identical prediction.

Let $m/B\to\alpha$, $a=1-\alpha\in(0,1)$, $c_*=\pi^2/8$. These parameters determine the two scaled losses.

Table~\ref{tab:place} isolates the effect of putting the rebuilding input on the line whose debits count as changes.

\begin{table}[htbp]
\caption{Limit of $B^2$ times the negative logarithm of the service factor. The last column also fixes the mean of $J$ at $1/2$.}\label{tab:place}
\centering
\begin{tabular}{@{}lcc@{}}
\hline
Input location&Readiness&Readiness and current\\
\hline
Line 1, coupled to change & $c_*(a^{-2}+1)$ & $c_*(4a^{-2}+1)$\\
Line 2, independent of change & $c_*(1+a^{-2})$ & $c_*(4+a^{-2})$\\
\hline
\end{tabular}
\end{table}
The entries give the limiting log loss scaled by $B^2$. The difference between placements in the last column is $3c_*(a^{-2}-1)$. A fixed $m$ gives no leading difference. The effect requires a macroscopic rebuilding need, or finer resolution than the leading scale. Without a current constraint, exchangeability gives identical readiness laws for the two placements. The difference appears when we require both readiness and the prescribed activity. The guard changes the assessed event. It does not physically reduce untested service unless readiness is enforced by an operative control.

\noindent\textit{Exact finite prediction.} 
With integer usable width $L=B-m$, a simple symmetric walk on deficits $0,\ldots,L$ holds at zero on receipts and dies at $L+1$. Its service root is $r_L=\cos(\pi/(2L+3))$. At zero average use the root is $d_L=\cos(\pi/(L+2))$. For the former, substitute the positive vector $\cos((j+1/2)\pi/(2L+3))$ in the tridiagonal matrix. For the latter, total use equals end deficit minus the number of spills. The current fixes spill frequency to zero in the shrinking window. In \eqref{flow} the limiting flows therefore exclude the holding edge. The positive sine vector on the remaining path gives $d_L$ for $L\ge1$ ($d_0=0$). This proof remains valid with periods. Independence now gives roots $r_L r_B$ for both placements without the current, and $d_Lr_B$ versus $d_B r_L$ with it. For the two equal-width sum and difference examples the roots are $d_B^2$ and $r_B^2$ respectively. In the difference case the two independent surviving laws have equal typical use, as is also seen from the stationary Perron flows.

\section{Interactions, pooling and leakage}\label{sec:interact}
In the fivefold comparison the stores operate separately during ordinary service, and excess stock spills. What changes if the stores can exchange stock, or if material leaks away between demands? The answer depends on how quickly the transfer or loss acts relative to the fluctuations that empty a store.

\subsection{Pooling at finite speed}
Partition carried stocks into pools. Within each pool let cell capacities be $a_iB$, $a_i>0$, $\sum a_i=1$. At each step a paid, possibly nonlinear redistribution conserves total stock, respects the capacities and contracts the range of $s_i/a_i$ by a uniform factor $\theta<1$. Follow it by the usual bounded ordered local debits and deposits, with spill at each individual wall. Initial stocks are full. Packet transfers between pools can be correlated with each other and the marks. All transfer overhead has already been charged. A physical implementation must be able to redistribute on this clock. For example, mixing a fraction $1-\theta$ toward the common fill fraction, or any greater state-dependent fraction, has this property. The unbounded reference word law remains independent of the current stocks until shortage.

\begin{thm}[Reduction to pooled currents]\label{loc:core-start-999}\label{pool}
Use total net use in each pool, with all covariances and cross-lags included. For these inherited pools the mean tests and the critical coefficient \eqref{law} hold on the totals, including any fixed convex readiness region of their critical deficits as in Section~\ref{sec:joint}. Without extra floors the bounded, strict-gap and exponential regimes of Theorem~\ref{th:inherit} also use the pool totals. A fixed per-cell guard adds at most a bounded margin when the cells start balanced. Exact finite-size factors still depend on the individual cell boundaries.
\end{thm}
\begin{proof}\label{loc:core-start-1002}
Before failure, the range after a step is at most $\theta$ times its previous value plus a constant $K$ bounding local packet changes in scaled units. Clipping is nonexpansive. Thus throughout a word every $s_i/a_i$ is within a fixed $D$ of the total, for instance $K/(1-\theta)+2K$ after enlarging $K$ to cover substeps. No local spill is possible below total $B-D$ after the attempted increment, and any local spill leaves total at least $B-D$. For an attempted debit a total above $D$ after that debit excludes any local shortage by the same range bound on the proposed values.

Couple the actual total with perfect pooled stores under the identical ordered packets. It never exceeds the ideal total with ceiling $B$. Until failure it dominates the ideal total with ceiling $B-D$ and a lower guard $D+1$, started at $B-D$. In the absence of spill, both totals take the same increment before the lower comparison clips. With spill the physical total is at least its comparison ceiling. A comparison debit staying above the lower guard therefore ensures the corresponding local debit. Shifting that guard to zero gives width $B-2D-1$. The argument holds at every prefix and in every pool. A common maximum $D$ suffices.

For joint tests the normalised difference between the real deficit and the smaller comparison deficit on the adverse side is at most $O(1/B)$. Shrink $G$ by $O(1/B)$ using its inner cube. For the upper comparison enlarge it if necessary. The two comparisons thus have the same limits by scaling, or first use fixed small dilations and then let them tend to one. The bounded-width change also leaves the exponential slope and the existence of a finite saturation size unchanged.
\end{proof}
For instance, equal and opposite deterministic uses on two ports exhaust the consuming port at every finite capacity if there is no mixing. A rapidly mixing pool has zero aggregate drawdown apart from bounded within-step demands. An interface that falls short of that consumption by at least a fixed $\eta>0$ per step fails within $\lfloor B/\eta\rfloor+1$ steps from a full port. The cumulative shortfall is decisive. With unit consumption, a transfer of $1-2^{-j}$ at step $j\ge1$ is strictly smaller at every step, yet the total shortfall stays below one. For a fixed rule, start the receiving store at two units. If its pre-payment stock is $1+x$, consume one, then transfer $1-x/2$ from the port that receives one per step, spilling unused supply. This leaves $1+x/2$ and both stores stay solvent. A stock-dependent rule that changes word probabilities requires its actual kernel.

\subsection{Fixed leakage or other uniformly contracting dynamics}
On each edge of a finite irreducible reference graph take a continuous, order-preserving stock map $f_e:\R_+^d\to\R_+^d$ with a common contraction factor $\kappa<1$ in the maximum norm, and a closed upward feasible set $D_e$ for all physical guards on that word. Extend the map monotonically to failed starts solely to define a comparison. Clip outputs at $B$ and keep the interior word law fixed. Any internal clipping must coincide with this model or be included in the resolved steps. These hypotheses allow coupled nonlinear maps. Define $A_i$ as the compact set of all limits of stocks from infinite past reference words ending at $i$, without capacity clipping. The sets solve
\[
 A_j=\bigcup_{e:i\to j} f_e(A_i).
\]
\begin{thm}[Permanent obstruction under contraction]\label{loc:core-start-1016}\label{contract}
The unrestricted factor can be approached from full, paid finite capacities if and only if $A_i\subseteq D_e$ for every outgoing edge at every $i$. When this holds, every word is feasible above one finite capacity. If it fails, a uniform strict gap holds even from full stock when the time limit is taken first. This alternative also holds under any fixed finite tilt on the same support for the normalised survival calculation.
\end{thm}
\begin{proof}\label{loc:core-start-1019}
Writing $C=\max_e\|f_e(0)\|_\infty$, a trajectory after $n$ edges lies below $\kappa^n\|s_0\|_\infty+C/(1-\kappa)$ in norm. Thus compositions on any fixed infinite past converge independently of the remote start. Compactness follows by extracting convergent suffixes over the finite alphabet, using the common geometric error. This gives the set equation and uniqueness by contraction \citep{citeHutch}. If all the guards pass, a full installation above $C/(1-\kappa)$ dominates a point in its initial $A_i$. Carry that point forward along the same word. Monotonicity and the ceiling preserve domination.

Otherwise, choose an attractor point that violates a closed guard and hence lies at a positive distance from it. After a transient depending on $B$, even the full start is bounded uniformly in $B$. A sufficiently long fixed suffix of the offending past takes every such bounded stock outside the guard in the unclipped comparison. A clipped path lies below it, so it too fails then or earlier. From every mode a bounded connecting path reaches the start of this suffix. The normalised probability of the entire forcing attempt is bounded below uniformly. Iterating blocks gives a strict exponential gap independent of $B$. A $B$-dependent transient has zero cost in this order of limits.
\end{proof}
With $f_e(s)=\max(0,(1-\ell)s-Y_e)$ and guard $(1-\ell)s\ge Y_e$, $0<\ell<1$, any repeatable sequence of unit debits with no receipt gives an obstruction, even with arbitrarily generous but bounded inflows elsewhere. A fixed leakage coefficient can therefore eliminate the inverse-square regime. The criterion requires a fixed guard as $B$ varies. Macroscopic guards are separate, and become impossible after the transient if they require stock proportional to $B$ under bounded inflow.

\subsection{Weak nonlinear leakage and exchange on the critical clock}\label{sec:weak}
Here the normalised critical deficits satisfy, up to killing,
\begin{equation}\label{weak}
 x_{j+1}=[x_j+Y_{j+1}/B+b(x_j)/B^2]_+ ,
\end{equation}
with componentwise lower reflection, $x_0=0$ and killing outside $G$. A bounded ordered word can be used if the additional drift is applied once and within-word errors in the interpolated driver vanish over fixed scaled intervals. Keep H1--H4 of Section~\ref{sec:data} for the reference law and the other lines. Use the bounded marks and readiness region of Section~\ref{sec:joint}. At the prescribed finite tilt, assume that both \eqref{eq:cut} and \eqref{eq:line} hold and at least one inherited line is critical. A failed replacement test would still force a losing word, and a positive mean on an unchanged line would still give the strict gap of Lemma~\ref{lem:price}. Take bounded Lipschitz $b$ on a neighbourhood of the box with a Lipschitz extension. Assume the reflected flows preserve order and are nonexpansive in the initial state under the maximum norm for a common driving signal. A sufficient condition on the nonnegative orthant is
\[
 b_i(x)=\ell_i(1-x_i)+\sum_{j\ne i} k_{ij}\varphi(x_j-x_i),
 \qquad \ell_i,k_{ij}\ge0,
\]
with $\varphi$ nondecreasing, Lipschitz and odd. Symmetric $k_{ij}$ give conservative exchange in common units. The physical proportional loss per period is $\ell_i/B^2$. The formula above can be continued outside the relevant box or truncated monotonically. For small Euler steps the map $x\mapsto x+\Delta b(x)$ is order-preserving and commutes with upward constant shifts up to a nonpositive error. Taking the positive part preserves both inequalities. This proves the claimed properties by passage to the reflected limit. At equal fill, the exchange term vanishes.

Assume $S>0$ and $V-C\tr S^{-1}C>0$ on the retained mark space, where the latter condition is vacuous in the absence of marks. Define $X_b^x=\dlt_x(X+\int_0^\cdot b(X_b^x(s))\,ds)$ and define $P_{G,b}$ as in \eqref{press} with $X_b^0$ replacing $\dlt_0(X)$. Define $\psi_{G,b}(m)$ by adding the constant $m$ to $b$.
\begin{thm}[Nonlinear critical transport]\label{loc:core-start-1039}\label{nonlin}
Under these assumptions the left side of \eqref{law}, for dynamics \eqref{weak}, is
\[
  -\min_z P_{G,b}(z)=
  \max_z\{\psi_{G,b}(Cz)-\tfrac12 z\tr Vz\}.
\]
It is finite and strictly positive, with the same lower time limit. No linearisation of $b$ about the full state is used.
\end{thm}
\begin{proof}\label{loc:core-start-1047}
The reflection map has uniform Lipschitz constant at most two on bounded time intervals. Picard iteration on short intervals and Gronwall's inequality give a unique continuous solution and continuous dependence on the driver. Euler approximation converges uniformly for convergent driving paths by bounding the error in the Riemann integral using the limiting modulus of continuity, then applying the same inequality. Thus the joint functional limit and exponential moment estimates apply on each fixed scaled time interval. The upper block proof of Theorem~\ref{main} applies by order preservation. Submultiplicativity gives $P_{G,b}$, and Gaussian translation gives the second expression. Nondegenerate noise and bounded drift give both a positive chance of failure in unit time and a repeatable successful tube.

\noindent\textit{Continuity at the upper boundary.} 
For a scaled domain $aG$ with $a$ close to one, Brownian scaling gives
$P_{aG,b}(z)=a^{-2}P_{G,b_a}(az)$ with $b_a(x)=a b(ax)$. To justify passage to the limit, we compare the laws under two drifts. The functions $\psi_{G,b}(m)$ for bounded $m$ are continuous in uniform drift distance. Indeed, compare drifts $d,d'$ at the evolving reflected state, stopping at exit. The stochastic exponential for the change in Brownian drift has $p$th moment bounded by
$\exp\{p(p-1)T\|S^{-1/2}(d-d')\|_\infty^2/2\}$ for $p>1$, using the supremum of the Euclidean vector norm. Boundedness gives the exponential martingale identity. Under that change the same reflected equation has drift $d'$ by Girsanov's theorem. Hölder's inequality and interchange of the two laws yield, in each direction,
\[
 \psi_{G,d'}(0)\ge(1-1/p)\psi_{G,d}(0)
       -(p-1)\|S^{-1/2}(d-d')\|_\infty^2/2.
\]
Use $p\to\infty$ with $p\|d-d'\|_\infty^2\to0$. Rates on bounded drift sets are uniformly finite by this inequality in the opposite direction with zero drift. Consequently $P_{aG,b}\to P_{G,b}$ locally uniformly. The residual Gaussian mark noise independent of $X$ has covariance $V-C\tr S^{-1}C>0$. Confining $X$ to successive tubes driving all coordinates downward, with total endpoint norm $O(T)$, gives
$T^{-1}\log\E[e^{z\tr Z(T)}\one_{\rm survive}]\ge c|z|^2-C_1|z|-C_2$
for integer $T$ uniformly on domains near $G$. Hence minimisers stay in a compact ball and the minima converge.

\noindent\textit{Return under the original dynamics.} 
Fix $a<1$ close to one. Use the zero-start paths surviving in $aG$ for $T$ units. By nonexpansiveness, a sufficiently small initial deficit requires only a fixed margin, independent of $T$. Enlarge the event into an open neighbourhood within $G$. During a further unit interval a sufficiently steep negative driving chord in every coordinate dominates the bounded drift. It stays below the starting deficits during descent and ends at zero after reflection. An open tube has probability bounded below and returns to a small box. Mark increments on the tube can be bounded because the joint support is full on the retained coordinates. The analogue of \eqref{join} now has the zero-start weighted probability in $aG$ in place of $a_T^{b'G}$, with no confined coordinates. Its log is bounded below by $TP_{aG,b}(z)$ by submultiplicativity. The uniform quadratic lower bound supplies a common minimising ball. Centre the block marks and remove the tilt exactly as in Section~\ref{lower}. This yields the opposite bound on sending $a\uparrow1$. 
\end{proof}

\subsection{An arbitrarily small leak can forbid the specified current}\label{sec:leak}
A singular joint law can change the conclusion of Theorem~\ref{nonlin}. Let a nonnegative vector $w$ satisfy $w\tr Y=h\tr H$ up to an endpoint potential. If the weighted extra net drain on every accepted step is at least $\eta_B>0$, summing the actual stock equations, including spill, gives
\begin{equation}\label{cutleak}
 h\tr\sum_{j=1}^n H_j\le O(B+1)-n\eta_B .
\end{equation}
Thus at each fixed $B$ the rate as the current window shrinks is $-\infty$, however fast $\eta_B$ tends to zero. This argument also allows conservative reallocations annihilated by $w$. It requires a deficit along the constrained combination, rather than a loss balanced by a new supply.

To locate the boundary, consider a physical test with an equally likely unit debit or receipt $Y=\pm1$ at each step, independently across steps. A real operation is counted on a debit, $J=(1+Y)/2$. The system would ordinarily perform half a change per step. A separate rebuilding test requires retention of $\alpha B$ units with $0<\alpha<1$. Write $a=1-\alpha$. Before each stroke, the system loses the fraction $\ell/B^2$ of its stock, with $\ell>0$. In \eqref{weak}, $b(x)=\ell(1-x)$, $G=[0,a]$, $H$ here denotes the rescaled centred current $2J-1=Y$, and $Z=X$ is a standard Brownian motion. There is no common failure weight in this example. For $\delta\ge0$ define
\[
  \Gamma_B^\delta=\limsup_{n\to\infty} n^{-1}\log
  \Pr\{x_j\le a\ (j\le n),\ \overline Y_n\ge-\delta/B\}.
\]
The guard is checked after each complete stroke and the initial state is full. For all sufficiently large $B$ this guard itself ensures solvency within the stroke.

\begin{thm}[Minimum shortfall and its cost]\label{loc:core-start-1080}\label{leak}
If $\delta\le\ell\alpha$, then $\Gamma_B^\delta=-\infty$ for all sufficiently large $B$. For $\delta>\ell\alpha$, the upper and lower time versions satisfy
\begin{equation}\label{slack}
 \boxed{\lim_{B\to\infty}-B^2\Gamma_B^\delta=
 \sup_{z\ge0}\{-P_{[0,a],b}(z)-z\delta\}<\infty.}
\end{equation}
The coefficient diverges as $\delta\downarrow\ell\alpha$. The minimum shortfall in the \emph{frequency of changes} is therefore $\ell\alpha/(2B)$ to first order, with the equality endpoint excluded at each large finite size. Ordinary service with just the continuous stock guard still has a finite inverse-square coefficient.
\end{thm}
\begin{proof}\label{loc:core-start-1088}
Summing \eqref{weak} gives
$\overline Y_n\le Ba/n-B^{-1}\overline{b(x_{j-1})}$.
Thus $\delta<\ell\alpha$ is excluded. At equality there is a strictly positive gap at fixed large $B$. From $x>a-1/(4B)$ a debit breaches the ceiling, while a receipt moves down by at least $1/(2B)$ for $B>2\ell$ and $B$ large enough to avoid clipping in this neighbourhood. Hence at least half the starting deficits, apart from a possible endpoint correction, lie below $a-1/(4B)$ or at its boundary. Their mean extra drain is bounded away from zero at fixed $B$. This excludes equality. The unmarked assertion follows from Theorem~\ref{nonlin} with no marks.

For $\delta>\ell\alpha$ the upper probability bound follows from the same weighted blocks with $z\ge0$, paying $e^{nz\delta/B^2}$ to remove the exponential. We justify the lower bound without independent mark noise. Take $\ell\alpha<\delta_0<\delta$, and a width $a'<a$ sufficiently close to $a$ that $\ell(1-a')<\delta_0$. Choose $x_*$ strictly inside $(0,a')$ with $b(x_*)<\delta_0$. On a unit interval drive the reflected process from zero into a small band about $x_*$ using a prescribed interior path and the driver equal to that path minus its integrated drift. Then keep it in the band, returning near the centre on each unit interval. The band can be narrow enough that $b<\delta_0-\eta$ throughout for some $\eta>0$. Conditional unit paths correcting the preceding small offset have uniformly positive tube probabilities by continuity and compactness. After entry, there is no reflection there and
\[
 X(T)-X(1)=X_b^0(T)-X_b^0(1)-\int_1^T b(X_b^0(s))\,ds .
\]
The initial driver is bounded on its tube. Consequently for integer $T$ the log weighted mass in the narrower interval plus $z\delta_0T$ is at least $T(\eta z-C)-C'(1+z)$ for $z\ge0$. The same constants work for all $a'$ sufficiently near $a$ and $\delta_0$ sufficiently near $\delta$ from below by choosing the band with strict slack.

Use the open enlargement and unit return of Theorem~\ref{nonlin}. In the log mass for a discrete block of length $N'$ include the linear term $z\delta_0 N'/B^2$. The above bound supplies a common minimising interval $[0,R]$ after taking large $T$ then large $B$. At a positive minimiser the tilted conditional mean of $\sum Y+\delta_0 N'/B$ is zero. If the minimum occurs at $z=0$, the conditional mean is nonnegative and the exponential weight equals one. The restricted block can still have probability less than one. Thus, by the bounded martingale law on centred deviations, under the changed measure, almost all histories meet the strictly looser $\delta$ condition for large durations, and undoing the shifted tilt costs only the negative log minimum up to a sublinear term. This is the lower bound with $a',\delta_0$. Let $a'\uparrow a$ and $\delta_0\uparrow\delta$. The drift comparison in Theorem~\ref{nonlin} uses only nondegeneracy of $X$ for local continuity, and the band gives the common minimising interval. This proves \eqref{slack}.

Finally, at $\delta=\ell\alpha$ the Brownian exponential is bounded by an endpoint factor $e^{za}$ times the product of unit interval penalties
\[
  \exp\left\{-z\left[\ell\int_0^1(a-X_b^x(s))\,ds+L(1)\right]\right\}
\]
on survival, where $L$ is the interval's increment of the reflecting regulator. The supremum over $x\in[0,a]$ of each surviving expectation tends to zero as $z\to\infty$. Otherwise, take a convergent sequence of starts and apply path continuity and the reverse Fatou lemma. Zero penalty would require the diffusion to stay at $a$ throughout, an event of probability zero. The bounded endpoint factor disappears in the long-time rate. Hence $\inf_{z\ge0}(P_{[0,a],b}(z)+z\ell\alpha)=-\infty$. Test each fixed $z$ and decrease $\delta$ to prove divergence.
\end{proof}
Counting a failed operation as a change would leave the drain unchanged. The system needs additional material, a measurable tolerance for the shortfall or a different physical coupling. For $\ell=0$ the equality case is possible and Theorem~\ref{th:current} applies. Thus even a limit of extremely small drain is singular under an exact rate requirement. With weak leakage and independently fluctuating marks, Theorem~\ref{nonlin} explains when a finite coefficient survives.

\subsection{The cost near the minimum sustainable shortfall}\label{sec:airy}
The divergence in Theorem~\ref{leak} has a calculable coefficient. Write $a_1=2.338107\ldots$ for the magnitude of the first negative zero of the Airy function $\operatorname{Ai}$.

\begin{cor}[Leakage at the reliability boundary]\label{loc:core-start-1112}\label{airy}
In the fair unit-stroke model of Theorem~\ref{leak},
\begin{equation}\label{airyformula}
 \lim_{\delta\downarrow\ell\alpha}(\delta-\ell\alpha)^2
    \lim_{B\to\infty}(-B^2\Gamma_B^\delta)
  = \frac{2a_1^3}{27}\ell^2 .
\end{equation}
This limit is taken after the time and capacity limits. It does not describe the first finite-size rounding of the impossibility threshold.
\end{cor}
\begin{proof}\label{loc:core-start-1121}
The drift of the translated process is $d(x)=z+b(x)$. Conjugate the reflected generator by $e^{-\int_0^x d(v)\,dv}$ as for \eqref{eq:brownrate}. The negative log weighted rate $-P_{[0,a],b}(z)$ is the lowest eigenvalue of
\[
 -\tfrac12\partial_{xx}+z b(x)+\tfrac12(b(x)^2+b'(x)),\qquad
 u'(0)=(z+b(0))u(0),\qquad u(a)=0 .
\]
Here the Gaussian factor has cancelled $z^2/2$. This regular Sturm--Liouville problem has compact resolvent and positive first mode by the variational argument for \eqref{eq:brownrate}. Subtract $z\ell\alpha$. The bounded potential $(b^2+b')/2$ shifts the eigenvalue by at most its maximum absolute value. With $y=(2\ell z)^{1/3}(a-x)$, the remaining operator is $2^{-1/3}(\ell z)^{2/3}(-\partial_{yy}+y)$, Dirichlet at $0$ and with a nonnegative Robin form contribution at the receding endpoint.

Its dimensionless lowest eigenvalue tends to $a_1$. For the upper bound use compactly supported approximations to the half-line ground state $\operatorname{Ai}(y-a_1)$. For the lower bound normalised minimisers of bounded energy have mass above $M$ at most $C/M$ and bounded derivative norm on each fixed interval. Local compactness and a diagonal subsequence therefore yield a half-line function with norm one, zero trace at zero and energy no larger than the lower limit. The decaying Airy solution with first zero at the boundary minimises this energy. Thus for $z\to\infty$ the excess eigenvalue is $A z^{2/3}+o(z^{2/3})$ with $A=2^{-1/3}\ell^{2/3}a_1$. For $s=\delta-\ell\alpha>0$, maximise $A z^{2/3}-s z$ to get $4A^3/(27s^2)$. Bounding by $A\pm\epsilon$ outside a fixed compact price interval, whose contribution is bounded, proves \eqref{airyformula}.
\end{proof}
Related Airy asymptotics occur in Brownian area calculations \citep{citeAiryprior}. Here the physical link is the identity relating the current shortfall to accumulated leakage and spill. A large positive price confines the reserve near the smallest permitted stock, despite the associated risk of losing readiness.
\section{From an unselected site to repeated changes}\label{formed}
So far we have taken the probabilities of successful operations as given. We now derive them for two devices. The relevant initial conditions depend on when observation begins. For one decision, we condition on the state after the device has paid for its observations. For a sequence of decisions, we begin at commissioning, when the device acquires and validates its operating records. For a population, we count every attempted installation, including those that never reach commissioning. The construction in Sections~\ref{d:block:10}--\ref{d:block:13} gives the local clocks, paid schedules and checks used below.

\subsection{Which changes can the device authorise?}
Call a proposed set of actions a bundle. Let $S_b$ be the probability of survival on the same boundary over the next horizon under bundle $b$, and let $F_{b,k}$ be the mean of its $k$th signed terminal margin. A margin measures how far a specified quantity lies above or below its required level at the end of the interval. We compare all bundles from the same state after deducting the cost of evaluation. An underline denotes a lower bound and an overline an upper bound. The proposed VCM rule compares each bundle with inaction, denoted by $0$. It selects the first maximiser of $\underline S_b$ among affordable bundles satisfying
\[
  \underline S_b>\overline S_0,\qquad
  \underline F_{b,k}\ge0\quad\text{for all registered }k .
\]
If no bundle qualifies, the controller leaves the system as it is. AFM uses the exact gradient of a stored surrogate loss $-\sum_k\omega_k\widehat F_{0,k}$ formed from the estimated baseline margins $\widehat F_{0,k}$, with the margin weights $\omega_k$ frozen at the decision.

\begin{prop}[What the proposed VCM gate guarantees]\label{loc:core-start-1143}\label{gate}
Fix finite memory and a finite library. Require paid guards and interval certification of all AFM hypotheses for the fitted loss. On joint coverage of rates, posteriors, trial transfer and any additional measured intervals used in the decision (probability at least $1-\eta_C$), every completed decision is feasible and measurable in the internal history. Every nontrivial choice improves survival over the paid baseline and satisfies all registered mean floors.

For an accepted AFM update with nonzero projected gradient and positive same-state comparator gain $\widehat\Delta_0$, the persistent surrogate gain is at least $c\widehat\Delta_0$, where $c=\widehat\lambda\kappa/3$ uses the AFM step and retention factors. A protected tolerance increases by at most twice the uniform endpoint error. If the three losses before transaction costs (baseline, comparator, projected) have errors at most $e$, and deployment changes the projected physical loss by $\Omega$, the delivered gain is at least $c\widehat\Delta_0-2e-\Omega$.
\end{prop}
\begin{proof}\label{loc:core-start-1148}
Guards apply before each debit and ties use a fixed order. The interval inequalities give $S_b\ge\underline S_b>\overline S_0\ge S_0$ and $F_{b,k}\ge0$. The separate survival test is essential because a positive mean terminal margin is compatible with earlier failure. Apply the AFM bound on persistent gain \citep{adaptAFM} to the fitted loss. Subtract the endpoint errors and the deployment increment. If the lower bound is nonnegative and $\widehat\Delta_0>2e$, dividing it by $\widehat\Delta_0+2e$ gives a lower bound on the true gain fraction.

The admission and release tests have separate error budgets. Theorem~\ref{d:rV47} relates their sampling probabilities to the coverage event used here.
\end{proof}

\begin{prop}[One improvement and subsequent funded changes]\label{loc:core-start-1154}\label{learning}
There is an open range of positive rates in the two-repair compartment for which an acquired, protected update and a tested material replacement together improve pathwise continuation over the matched replacement alone. The protected behaviour is unchanged at ideal calibration and stays within the certified tolerance at finite accuracy. In the stationary two-orientation construction with a fixed registry, one paid protected record and independent fair challenges, the probability of completing any finite number of joint handoffs is positive.
\end{prop}
\begin{proof}\label{loc:core-start-1157}
With competing repair and damage rates $r_i,h>0$ the chance that repair $i$ wins by time $t$ is $R_i=r_i(1-e^{-(r_i+h)t})/(r_i+h)$. In the first construction $r_i$ increases with parameter $\theta_i$. With independent repair clocks, joint success before the extra learning delay is the product of constructor survival, catalytic success and $R_1R_2$. The protected context reads the first channel only. Its nonzero derivative removes the first coordinate in the projection. The calibrated four-margin calculation gives a strict increase in $R_2$ with the other factors fixed. A sufficiently small positive extra hazard and delay preserve this strict gain. The comparison with no action and all four terminal floors also have strict slack. The paired trials, error enclosures and common finite reserve that realise these inequalities are given in Sections~\ref{d:block:8} and~\ref{d:block:9}.

For repetition, let $J_D$ be the restriction of the return law in Theorem~\ref{rV16} to joint retuning and transfer, with the actual updated traces retained. The acquisition experiment supplies certified intervals for both orientations on a paid event of positive probability. Conditional on a ready start, a reversal has probability $1/2$ and the productive assay on that reversal has probability $u_H>0$ conditional on no holding loss or input during the test. On that branch prescribe the certified write, promotion, test, readmission, erasures, restoration and refill. If the remaining $L$ jumps each have an interval of width $\delta$, desired rate at least $r_*$ and total rate at most $R^*$, and fixed waits total $T_w$, then for a deadline covering the schedule
\[
 J_D(x,\mathcal R_{\rm opposite})
 \ \ge\ (u_H/2)(r_*\delta e^{-R^*\delta})^L e^{-R^*T_w}>0 .
\]
As in \eqref{d:vtag:32l}, the $L$ jumps exclude the scored assay. Its duration enters $T_w$. During that test $R^*$ bounds the hazards of holding loss and input, since $u_H$ already accounts for the assay chemistry. In each remaining jump interval we require exactly the specified jump. During other waits we exclude unscheduled events. Both orientations have the same protected line. Positive trace weights leave its projector unchanged. Applying the return product from each newly installed state establishes finite repetition without assigning positive probability to infinite service.
\end{proof}

\subsection{Entry and the working law}
In the catalytic device C, a spare takes over the working role of a tip. In the exchange device X, two members change the lottery that allocates maintenance. We use the independent local deposition and contact laws, bounded physical ports, isolation, finite clocks, guarded expenditures and stationary calibration of the two constructions in Sections~\ref{d:block:10}--\ref{d:block:13}. Fix $0<\eta<1$ for lifetime error, $0<\epsilon_0<10^{-4}$ for report accuracy, and a finite certification horizon $r_0\ge1$. Paid decisions include the protected segments, deletion, four terminal tests, comparison with direct and extra-trial actions, physical correction and restoration. The simultaneous fixed-level confidence statement extends through $r_0$. Lifetime error uses the probabilities of reaching later trials.

Let $x,y$ be the deposition intensities at the two seats and along an insulated trench of $d\ge2$ links. The processor has its own independent supply. Denote by $p_0$ the lower conditional probability of each of at most $D_0$ first-layer choices for the blank machine, and by $\gamma_0>0$ the probability of supplying the primer. After startup, an opportunity has probability $u$ and fresh production after service has probability $q$, with independent flags. For each device $i$, the bounds on the return probabilities below use a lower constant $l_i$ and an upper constant $D_i$. Put $l_{\mathsf C}=.79$, $l_{\mathsf X}=.91$ and $D_{\mathsf C}=.820$, $D_{\mathsf X}=.951$.

\begin{lem}[From working material to a powered return]\label{loc:core-start-1173}\label{transfer}
At fixed size under these contact and clock assumptions the funded construction has a covered commissioning row $\nu_A$ of mass $p_A>.995$. Let $K_b$ restrict one powered return to correct retention on a stay ($b=0$) or correct change on a reversal ($b=1$), including disposal, fresh route admission when needed and restored work. Exclude the separate upstream gate. In plant $i$, $K_b\one\ge l_i\one$ on covered starts. Hence for each finite string,
\[
 \nu_A K_{b_1}\cdots K_{b_r}\one\ge p_A l_i^r .
\]
For the padded discrete construction the primary, re-engaged and verified laws have finite matrices. With $A=(K_0+K_1)/2$ or the actual powered re-engagement matrix and $A^+$ its locally correct restored turns,
\[
 l_i\one\le A\one\le D_i\one,\qquad A^+\one\ge (l_i/2)\one .
\]
\end{lem}
\begin{proof}\label{loc:core-start-1183}
The conditional bounds follow from the simultaneous construction in Theorem~\ref{d:th:paid}. It gives strict conditional return bounds $.794$ and $.928$ with the cost of commissioning charged separately. The incumbent maintains service during acquisition. The compulsory exposure before each report bounds the error for each test the system reaches. For re-engagement, the physical latch checks the detent, structure, paid closure and record spans. The latch cannot certify the inference itself. Even if validation is misleading, these checks preserve the immutable table, the protected span and the local paths used to bound the next return from below. Verified histories impose the additional correctness restriction. We multiply the conditional bounds from successive installed states, including the probability of one half for a reversal. The final physical races give the upper bounds.

Record all relevant controller, contact, clock and stock states at the common observation time. Integrate the within-period holding times as in Theorem~\ref{rV16} and compose deterministic closures in order. This reduction requires only discrete registers or a single protected span on which all positive trace weights induce identical future decisions. Arbitrary analogue residuals need not admit this reduction.
\end{proof}

\begin{thm}[Emergence and renewal on a single boundary]\label{loc:core-start-1189}\label{emerge}
For each physical length $L$ there are finite cavities, finite resources and positive rates with strict operating margins in the stated family for which the following assertions hold together. No processor, chosen program, protected reference, hidden-law information or adaptive rule is installed initially. A working material entry reaches covered commissioning with probability $p_A>.995$. Each covered funded draw, conditional on either relative sign, has matched return probability at least $l_i$ in plant $i$. On a reversal meeting the criteria of Theorem~\ref{d:rV1}, the persistent update retains more than $99\%$ of the reduction in fitted loss achieved by the unrestricted comparator at the same state. For every finite $m\ge2$ and the specified small positive intensities, an unselected site supports startup and $m$ successive correct reversals with fresh supply with probability at least
\begin{equation}\label{mass}
             c_* x^2 y^d (p_0^{D_0}/2)\,\gamma_0 p_A (u q l_i/2)^m ,
\end{equation}
where $c_*>0$ is independent of $x,y,m$ at fixed growth margins. The same process gives the primary service, operative return and verified return laws, with their own supply thresholds and population comparisons below. Its probability of uninterrupted service forever is zero.
\end{thm}
\begin{proof}\label{loc:core-start-1196}
The formation experiment in Theorem~\ref{d:rV1} supplies the same inactive learning hardware to each region. Here the probability in \eqref{mass} includes assembly of the processor itself. Fix counts, precision, memory and the padded schedule before sampling. Lemma~\ref{transfer} gives the three conditional bounds using separately prepared copies for the comparisons. The claims apply on the covered states, with the realised expenditures and deadlines. The processor starts with blank sample registers. Conditional on its first layer, make the sum of copying and attachment error bounds over its finite number of sites at most $1/2$. This gives the factor $p_0^{D_0}/2$. Requiring the two seats, the $d-1$ internal rough faces and a separate capture contact gives the factor $c_*x^2 y^d$ by the local adhesion bounds. Failure to acquire a required contact prevents the corresponding event. At fixed size, the additional exponent of the intensity of processing material is the minimum number of occupied positions among compatible circuits. The detailed contact, cost and timing estimates are in the same construction.

For deposited layout $\omega$ of probability $\pi_\omega$, write $\alpha_\omega$ for its initial row, $B_\omega$ for the founding kernel, $U_\omega$ for charged commissioning and priming, and $P_\omega$ for service including the passive states. The common path law is
\begin{equation}\label{wholepath}
       \Pr(F_n)=\sum_\omega\pi_\omega\alpha_\omega B_\omega U_\omega P_\omega^n\one .
\end{equation}
Shared inputs remain state variables. No factor is normalised on eventual success. Restrict the first factors to the constructive event just described. Write $\mathcal E$ for the covered instrument states of Lemma~\ref{transfer}. At each such start the reversal branch returns mass at least $l_i$ to $\mathcal E$ conditional on the reversal and a paid opening. Require an opportunity, a reversal, this verified return and fresh production. With the primer available, one withdrawal followed by one output restores the ability to pay the next opening. Thus each step returns mass at least $u q l_i/2$ to the same funded class, including the factor $1/2$ for the sign. Induction gives \eqref{mass}. Retain all edges for primary service or restrict the same products to the specified returns. The obligatory final races bound the conditional service probability by $D_i<1$, hence the probability of $n$ uninterrupted demands after entry by $D_i^n$.
\end{proof}

With passive service mass $b<l_i$, a reachable powered root $v$ and a filled slot, the respective one-slot factors for a funded deployment and for staying funded under greedy timing are $uqv$ and $(1-u)b+uqv$. The former requires deployment every period. The current service can also succeed with no receipt. For independent receipts, the supremum of the return factors over finite capacities has the following form. The variable $z$ weights the use of one packet, so a receipt contributes its reciprocal. The two choices when an opportunity arrives give the maximum inside the braces.
\[
 \min_{0<z\le1}(1-q+q/z)\{(1-u)b+u\max(b,vz)\}.
\]
At each opportunity the system can either bypass deployment or pay for it. The stock increments in the two cases differ by one. The finite-capital argument in Theorem~\ref{d:th:balance} approaches this price with finite stores and payments in the required order. The minimum equals $R=(1-u)b+uv$ exactly for $q\ge uv/R$, by the derivative at $z=1$ and convexity in $\log z$. At $u=.5$ the threshold is $v/(v+b)$. In the numerical regime of Table~\ref{d:tab:enclose}, $v\ge l_i$ and the passive ceilings are $.42$ for C and $.501$ for X. The threshold is therefore at least $.79/(.79+.42)$ in C and $.91/(.91+.501)$ in X. Both exceed $q=.60$, so neither device attains the unrestricted rate. At $u=q=.995$ the one-slot factors for matched operation with replenishment have lower bounds $uql_i$ of $.78211975$ and $.90092275$, respectively. These guarantees exceed the respective locked-setting ceilings $.779$ and $.501$. Removing supply precludes indefinite repetition of powered transfers from a finite endowment. A permanent independent loss of the link instead gives a passive tail from the first break. The accompanying proofs give the exact timing, loss and change-frequency calculations and the separate tests for additive, reset and modulated supplies.

\subsection{Which changes carry a fresh supply?}

A new setting can draw on a packet retained from an earlier period. To see the cost of requiring immediate replacement of that packet, we count the same changes a second time and require a fresh receipt in the period of the change.
\begin{cor}[Two counts on one apparatus]\label{loc:core-start-1215}\label{rS30}\label{cor:twocurr}
Use the independent inlet with $0<u,q<1$ and $0<b<v$. At balance we have $q=d=uv/R$, with $d$ the opportunity frequency under continuing service. Start the clock at actual access to an irreducible powered block of root $v$ with a positive marked edge, or include a fixed paid access word. We count paths that remain in this block. For a closed operative block, we can also include primary exits into passive disability. The assertion is per block. Charging an unbounded waiting prefix to age requires Theorem~\ref{paths} with the appropriate entry clock.

With left and right Perron vectors $\ell,h$ normalised by $\ell\tr h=1$, put $\omega=\ell\tr A^+h/v$ and let $V_+$ be the long-run variance of the change indicator per powered step under the normalised powered law. Count (a) correct changes with re-engagement, allowing the next opening to draw on carried or later supply, or (b) those changes receiving a fresh packet in the same period. At the respective reference frequencies $r_a=d\omega$ and $r_b=d^2\omega$ imposing these frequencies as lower bounds gives
\begin{equation}\label{eq:two}
\begin{aligned}
 \lim_{B\to\infty} B^2[\log R-\Gamma_B(r_a)]
    &=d(1-d){\cal K}\left(
         \frac{d(1-d)\omega^2}{2[dV_++d(1-d)\omega^2]}\right),\\
 \lim_{B\to\infty} B^2[\log R-\Gamma_B(r_b)]
    &=d(1-d)\pi^2/4 .
\end{aligned}
\end{equation}
The first coefficient is strictly larger. The same holds for two-sided windows of the respective marks. With an appropriate paid fill, (a) can require positive stock at every step. In (b) one can require subsequent use in order up to a bounded terminal remainder at each fixed capacity.
\end{cor}
\begin{proof}\label{loc:core-start-1230}
Normalise $(1-u)bI+uA$ by its right vector. Opportunity $f$ and production $a$ are independent Bernoulli flags of mean $d$, independent of the potential sequence of powered moves. The sequence advances by one transition with weights $A_{ij}h_j/(vh_i)$ split by marks when $f=1$. Net use $f-a$ has variance $2d(1-d)$. In stationarity the conditional mean of count (a) is $\omega\sum f$ and its conditional variance is $V_+\sum f+o(n)$ uniformly for counts through $n$ by separating bounded counts. Thus the variance rate is $dV_++d(1-d)\omega^2$ and the covariance rate with use is $d(1-d)\omega$. In (b) the conditional mean is $\omega\sum fa$. Now $(f-a)fa=0$ and different flags are independent across periods. The covariance vanishes, while independent thinning gives positive variance.

A missed opportunity has normalised mass $b/v<1$, passive mode transition and stock gain at most one. Lemma~\ref{lem:softlimit} applies without advance knowledge of production. Starting with one packet, the system reaches full stock after $B-1$ passive periods with no opportunity and successful capture in each period. At any fixed size this event has positive probability. Keeping one extra unit on all reference lower paths enforces the optional floor and costs a bounded width. The upper bound is unchanged. For (b), withdrawal precedes receipt. With oldest-first withdrawal and no displacement of old units on overflow, at most $B$ such receipts remain unused at termination. A fixed number of further openings can use a reserve or a last production. The closed-component activation and next-use checks follow from the covered-start bounds and closure verification in Lemma~\ref{d:lem:finite}.

For a primary exit, under weight $\exp\{z\sum(J-r)/B\}$ the normalised passive factor is at most $(b/R)\exp(|z|\|J-r\|_\infty/B)$, uniformly below one for large $B$. The first exit costs a bounded factor. The weighted prefix bound has per-step factor tending to one, so summing over exit positions leaves its exponential bound unchanged. Paths without an exit give the lower bound. Theorem~\ref{th:current} now gives both coefficients and their strict ordering.
\end{proof}

\subsection{Comparing occupants and survivors}\label{competition}
For observation at a random time, let $\alpha_\omega$ be the unconditional entry row after commissioning for each layout in this calculation. Let $Q_\omega$ include removal and let $d^0>0$ be mean nonoperating time per cycle, including failures and clearance. For a duration column $d_{\omega,J}$ spent in class $J$ per attempted period, including the final attempt, set
\[
  w_J=\sum_\omega\alpha_\omega(I-Q_\omega)^{-1}d_{\omega,J}.
\]
Write $w$ for the corresponding time in all occupied states. Under independent regeneration with finite mean length, summing age rewards and dividing by cycle length gives $w_J/(d^0+w)$ across sites and $w_J/w$ among occupants when $w>0$. For a unit-time observation at a specified age, use \eqref{eq:Z} with occupation edges and the actual further test, divided by $d^0+w$. Unconditional costs include rejected attempts. For entry bill $c_\omega^0$ per layout and operating cost column $c_\omega$, sum the expected founding bill and $\sum_\omega\alpha_\omega(I-Q_\omega)^{-1} c_\omega$, including removal, before dividing by mean cycle length. For a cohort through age $n$ use the undiscounted service law and the first $n$ terms of its geometric series. When $Q_\omega=\xi P_\omega$ with common $\xi>0$, age-specific log factors shift by $\log\xi$ if terminal support is unchanged and the denominator has zero log rate. Summing over ages is a different operation.

\begin{cor}[Competition under a single grip]\label{loc:core-start-1245}\label{grip}
Give the two devices and their rivals the same report interface, work limit, primed slot and compulsory grip on the next inlet. A change can lose this grip permanently after service. The full device delivers at least $m$ normal pulses with no lateral displacement, giving retention at least $1-e^{-\kappa m}$ at measured binding rate $\kappa$ per pulse. Set $L_F=uq l_i(1-e^{-\kappa m})$. Suppose a rival retains the grip with conditional probability at most $\sigma$ on serviced changes at every reached active history. The fair old-setting ceiling is $B_i=.779,.501$ in C and X respectively and the upper bound after loss is passive service $b$. Put $R_B=B_i+(D_i-B_i)\sigma$.

At the high-supply settings with $L_F>.77$ and $R_B>b$, require at least $1/32$ correct renewed changes per period and test two more at the end. Use the actual common finite work cap. If the least entry exponents for the constructive event and the rivals are $\beta_F,\beta_B$, their respective log factors are bounded below by $\log L_F-\beta_F$ and above by $\log R_B-\beta_B$. In particular, a sufficient condition for a strict advantage is
\begin{equation}\label{eq:jointgap}
 \beta_F-\beta_B<\log(L_F/R_B).
\end{equation}
\end{cor}
\begin{proof}\label{loc:core-start-1253}
Impose matched service, opportunity, retention and receipt every period. These branches have mass at least $L_F^n$ conditional on working entry. Without a correct change such a step requires a stay, of mass at most $1/2$. Weight turns by $z=1/2$. The total weighted mass per step is at most $(1+z)/2$, hence paths below the threshold have mass at most $[2^{1/32}(1+z)/2]^n$ with base below $.77$. The terminal test has conditional probability at least $(L_F/2)^2$. For the rival, let $a,t$ be the service masses without and with a change, conditional on the active history before the draw. Then $a\le B_i$, $a+t\le D_i$ and $a+\sigma t\le R_B$. Including the first permanent loss gives at most $R_B^n+\sum_{j=1}^n R_B^{j-1}b^{n-j}$ before imposing other tests. The bounds are conditional on each history, so extra memory or forecasting cannot remove the restriction. Multiply by entry masses and apply Theorem~\ref{paths} on finite graphs. The direct bound on a rival needs no finite memory assumption.
\end{proof}

All other layouts enter \eqref{eq:central} with their own costs. A rival reproducing all observable consequences can tie by Theorem~\ref{nog}, and one with a lower cost can have a strict advantage. The independent-site calculation in Theorem~\ref{d:th:increase} also gives an interval where the strict comparison and an increase of active share with supply hold together, under its fixed clearance, erosion and dilution assumptions.

A larger exponential factor need not imply more time in service. The difference depends on what remains possible after losing the grip.

\begin{cor}[Occupation from a working start]\label{loc:core-start-1261}\label{tenure}
Start each competitor under its actual working law with one primed slot. Count each unit period at its start, including a failed last attempt. An empty store alone does not disable a mechanism. Split the physical continuation matrix before independent erosion into active transitions $U$, exits into disability $W$ and disabled transitions $V$, with no returns from disability. Let $\xi=.99$ be erosion survival. For the normalised row $\mu$ of expected active visits put $a=\mu U\one$ and $h=\mu W(I-\xi V)^{-1}\one$. For the full device's active duration $A_F$ and rival total duration $T_j$,
\[
 A_F>T_j\quad\Longleftrightarrow\quad
 a_F>\frac{a_j+h_j}{1+\xi h_j}
 \quad\Longleftrightarrow\quad h_j<\frac{a_F-a_j}{1-\xi a_F}.
\]
The comparison is pointwise in the rival. Equality with an unattained supremum can give strict superiority over each rival, whereas a uniform positive gap requires strict separation from the supremum.
\end{cor}
\begin{proof}\label{loc:core-start-1270}
From initial active row $\nu$, expected active visits are $\nu(I-\xi U)^{-1}=A\mu$ by the geometric series. It converges even with retained history, since the substochastic operator on bounded functions has norm at most one before erosion. Thus $A=1+\xi Aa$, and permanent exits add $\xi Ah$ visits, giving $T=(1+\xi h)/(1-\xi a)$. Cross multiplication proves both tests. If disability is reversible, use the whole matrix with actual returns.

Under the grip conditions of Corollary~\ref{grip}, the active bounds imply $a_F\ge L_F$ and $a_j\le R_B$. They do not control $h_j$. The exchange example in Section~\ref{d:num:C183} uses a different parameter setting. There, $L_F>.501=R_B$ while $a_F\le.731685121$. A rival has a lower matrix with first row $(p,p)$, $p=.4748990502004749$, and disabled survival $b_0=.4998$. Its duration is at least $(1+.99p/(1-.99b_0))/(1-.99p)$. Consequently $A_F\le3.62803<3.64372\le T_j$. This compares the full device's active duration with the rival's total duration. It leaves the ordering of their total lifetimes open.
\end{proof}

\subsection{Which sizes and which classes survive?}
Two experiments isolate the role of entry costs. In the first, we draw the capacity once before service starts and ask which sizes dominate the surviving population. In the second, we vary the entry law between cohorts at each fixed capacity and measure the cost of a sustained rate of change.

\begin{thm}[Size and frequency of long histories]\label{loc:core-start-1279}\label{rS16}\label{th:mix}
Consider a size family with common local laws under H1--H4, integral capacities $B\ge1$, and formation and filled-entry mass
\begin{equation}\label{eq:fabric}
       \pi_B=\exp[-\kappa B^\gamma+o(B^\gamma)],\qquad \kappa,\gamma>0 .
\end{equation}
A fixed additional price multiplies all masses. Rates concern elapsed demands from entry. Let $Z(n)=\sum_B\pi_B S_B(n)$. Under the critical case of Theorem~\ref{th:inherit} set
\[
 b_n=\left(\frac{2\chi n}{\gamma\kappa}\right)^{1/(\gamma+2)}.
\]
Then
\begin{equation}\label{eq:sizecrit}
 -\log[Z(n)/R^n]\sim (1+\gamma/2)\kappa b_n^\gamma,\qquad
 B/b_n\longrightarrow1\ \text{in probability given the counted history}.
\end{equation}
Under the surplus case (iv) the corresponding conclusions are
\begin{equation}\label{eq:sizesurp}
 b_n=\log n/\alpha,\qquad
 -\log[Z(n)/R^n]\sim\kappa b_n^\gamma,\qquad
 B/b_n\longrightarrow1 .
\end{equation}
Under regime (ii) of Theorem~\ref{th:inherit} a sufficiently large accessible size gives $Z(n)=\Theta(R^n)$. A failed replaceable-port test gives a strict exponential gap uniformly. For a failed mean test on hard service the gap is uniform at fixed capacity in the limit defining $L_B$. A size mixture also has a strict exponential gap if $\gamma\ge1$. For $\gamma<1$ large paid initial stocks can mask the latter deficit in a cohort. Size-conditioned results about individual renewable capacity do not change.
\end{thm}
\begin{proof}\label{loc:core-start-1301}
In the critical case take the nearest integer to $b_n$ for a lower bound using \eqref{eq:uniform}. For the upper bound replace $\kappa,\chi$ by slightly smaller positive numbers. The minimum over $B>0$ of $\kappa B^\gamma+\chi n/B^2$ occurs only at $b_n$, by differentiation, with the displayed value. To sum the estimates, retain an arbitrarily small positive part of $\kappa B^\gamma$ for a summable envelope, and use the minimum for the remainder. The finitely many small sizes decay strictly faster by monotonicity and the upper bound at one sufficiently large size. Restoring the coefficients by continuity proves the first assertion. In units $B/b_n$, the objective divided by $\kappa b_n^\gamma$ is $x^\gamma+\gamma/(2x^2)$, strictly above its minimum outside any fixed neighbourhood of one, including both tails. Keeping the perturbation small proves concentration.

In the surplus regime, choose $B=\lceil(1+\epsilon)b_n\rceil$ in the lower bound with sufficiently small $\delta$. Then $n e^{-(\alpha-\delta)B}\to0$. Up to $(1-\epsilon)b_n$, the upper bound pays at least $n^c$ in the negative log for some $c>0$. Above that cutoff sum the formation tail, again keeping a small summable part. Let $\epsilon\downarrow0$. The tail above $(1+\epsilon)b_n$ is exponentially smaller on the scale $b_n^\gamma$ than a lower bound taken closer to one. This proves both conclusions. The finite-threshold and severance assertions use the uniform block bounds. For positive mean, split at $B=\epsilon n$. The price estimate in Lemma~\ref{lem:price} is exponentially small below the split for small $\epsilon$. Above the split sum the formation tail. For $\gamma<1$ an installation initially containing $nK$ units per port can pay every inherited debit for $n$ demands at subexponential formation price, if the replaceable ports pass. This is possible even if the installation never replenishes its stores.
\end{proof}

\Needspace{9\baselineskip}

\begin{cor}[Joint price of formation and a sustained rate of revision]\label{loc:core-start-1309}\label{rS42}\label{cor:formedcurrent}
Fix a finite list of disjoint classes of formation outcomes $i$. Use a common demand interval and a common external test of actual renewal with target $r$. Each class obeys Theorem~\ref{th:current} at a finite price $t_i$ giving this target, or the corresponding experiment of Corollary~\ref{cor:twocurr}. Its log factor at the prescribed rate with unlimited storage is $G_i=g_i(t_i)-t_i^{\mathsf T} r$. Denote its current coefficient by $C_i$. A measured, uniformly positive further-use test on the lower events is permitted. For each fixed size $B$, include the cost of every entry condition, including rejected commissioning paths. Write $a_i(n,B)$ for this entry probability at horizon $n$ and capacity $B$, $D_i(B)$ for its exponential cost per period and $d_i^{\,0}$ for the limiting scaled cost. Assume
\[
  \lim_{n\to\infty}-n^{-1}\log a_i(n,B)=D_i(B),\qquad
  B^2D_i(B)\longrightarrow d_i^{\,0}<\infty.
\]
Use time since entry. All post-entry laws in the class are fixed as $n$ varies. A fixed price at each $B$ has $d_i^{\,0}=0$ and must still be retained at finite ages. For each class use a specified start or a mixture of starts with the same upper and lower bounds on the exponential scale, including paid access to that start. Let $Z$ be the sum of the joint masses before selecting a working entry, with the current window of \eqref{rate}. For $G_*=\max_i G_i$,
\begin{equation}\label{eq:jointnew}
 \boxed{\displaystyle
 \lim_{B\to\infty} B^2\left[G_*-
 \lim_{\epsilon\downarrow0}\limsup_{n\to\infty}\frac{\log Z(n,B,\epsilon)}n\right]
  =\min_{i:G_i=G_*}\{d_i^{\,0}+C_i\}.}
\end{equation}
One can include other outcomes with a uniform strict upper gap from $G_*$. A competing class without such a bound must be assessed separately. The formula covers only the specified union. An unconditional comparison must also account for untested alternatives.
\end{cor}
\begin{proof}\label{loc:core-start-1324}
Multiplication conditional on entry gives \eqref{wholepath} with the current restriction. The sum lies between its largest term and that term multiplied by the number of terms. Taking the upper time limit and then the decreasing windows therefore gives exactly $\max_i(\Gamma_{B,i}(r)-D_i(B))$. Use the actual mixture within a class if different covered starts have different costs. Here the block bounds are uniform on the allowed starts, including any fixed-size paid finite access prefix. A further task with the stated lower support bounds leaves the coefficients unchanged. An inferior $G_i$ cannot maximise for all sufficiently large $B$. Substitution of Theorem~\ref{th:current} proves \eqref{eq:jointnew}. For stationary age-specific comparisons remove a common erosion factor $\xi^n$ first, $0<\xi\le1$, and require the cycle denominator to have zero log rate in $n$ at each $B$. This follows for the bounded-duration, positive-clearance examples of Section~\ref{competition}.
\end{proof}

\bookpart{costproof}{Storage, access and work}
  {A shortage can arise because a payment falls due too early, because a reserve runs down over many uses, or because a successor loses access to the stored resources.}
  {We separate these causes. Sections~\ref{d:S:probes} and~\ref{d:S:bounds} give the finite path and storage arguments. Section~\ref{sec:worknew} states the additional calibration required to express work in joules. Section~\ref{sec:alternatives} allows a device to depart from the prescribed route at a cost.}

\section{Readiness, sparse demands and finite paths}\label{d:S:probes}
A store that meets the present demand may still lack the resources for the next change. The distinction can be seen without taking a diffusion limit. The following calculations also explain why the initial state enters a rate calculation even if the operating law is time homogeneous.

All probabilities include failed attempts unless we specify a conditioning event. For a finite chain, the scores in \eqref{oneprobe} and \eqref{every} ask different questions. Given service through step $n$, $C_n$ measures the chance of meeting one demand after those $n$ quiet steps, whereas $R_n(D)$ requires readiness from the start through every checkpoint. Their common denominator $uK^n\one$ must be positive. The quiet service matrix $K$ determines which states are reachable from the initial distribution $u$. The challenge matrix $A$ determines the set $D$ of states where $c=A\one$ meets the required reliability $c_0$.
\begin{prop}[Exact cost of retaining an unused option]\label{loc:core-start-1340}\label{d:prop:unused}
For finite states let $\lambda$ be the largest Perron root of a block reachable under $K$ from $u$, and $\lambda_D$ the analogous root in the restricted graph with start $uP_D$. For $\lambda>0$,
\[
 \lim_{n\to\infty}-n^{-1}\log R_n(D)=\log(\lambda/\lambda_D)
\]
with infinite loss if $\lambda_D=0$. Loss vanishes precisely when a whole reachable $\lambda$-block survives inside $D$ and can be entered through $D$. For primitive $K$, $C_n$ tends to $\ell\tr c/(\ell\tr\one)$, with $\ell$ its positive left Perron vector. Thus even a positive limiting ability at one arbitrary date can coexist with exponentially unlikely uninterrupted readiness.
\end{prop}
\begin{proof}\label{loc:core-start-1347}
A finite positive path entering a maximising block gives a constant times its root to the remaining length by comparison with its positive right vector. The upper bound follows from triangular decomposition with at most polynomial factors. A proper principal submatrix of an irreducible nonnegative block of positive root has strictly smaller root, by Perron comparison. These facts give the equivalence even with periods. The last statement follows by the rank-one limit for a primitive matrix.
\end{proof}
\subsection{How unexercised capacity affects a later history}
A hypothetical test leaves the quiet history intact. A real request can change how well the system handles the next one. Use a common period duration and let $H$ be the kernel of successful responses to real requests, retaining the actual end states. If only the present transfer is required, the end state must record any remaining recovery delay. If full restoration is due within the period, include it in $H$. There is no retrospective credit for a missed deadline.

\begin{prop}[Response to sparse demands]\label{loc:core-start-1353}\label{d:prop:sparse}
Let the quiet law $Q$ be stochastic with $Q^k\to\one\pi$ geometrically, allowing transient states. Let $H$ be substochastic. Independent requests with probability $p$ give $M_p=(1-p)Q+pH$. Put $a=\pi H\one$ and $b_k=\pi H Q^k H\one$. Near $p=0$ the loss per period is
\begin{equation}\label{d:sparse}
 -\log\rho(M_p)=(1-a)p+
 \left[\frac{(1-a)^2}{2}+\sum_{k\ge0}(a^2-b_k)\right]p^2+O(p^3).
\end{equation}
The two terms can be measured by isolated probes and pairs of probes at different separations, without fitting long histories.
\end{prop}
\begin{proof}\label{loc:core-start-1361}
The simple root at one is isolated in modulus. Normalise its right vector by $\pi h(p)=1$. The first derivative of the root is $a-1$ and
$h'(0)=\sum_{k\ge0}(Q^k-\one\pi)H\one$, from the first-order eigenvector equation. The coefficient of $p^2$ in the root is $\pi(H-Q)h'(0)=\sum_k(b_k-a^2)$. Expand the logarithm. Geometric convergence justifies the sums. The perturbed right vector is positive for small $p$, so every starting law has this exponential factor.
\end{proof}
If an isolated demand always succeeds and recovery needs $D$ quiet periods, with no second success before restoration, $b_k=\Pr(D\le k)$ and the coefficient is $\E D$ whenever the proposition applies. With deterministic $D=d$, renewal from the ready state gives $\lambda=1-p+p((1-p)/\lambda)^d$. Conversely, a challenge that improves readiness can give $b_k>a^2$. The paired measurements determine the sign of this contribution. Even an ordinary device with a recovery delay reproduces the first example. For a primitive killed quiet kernel $K$ of root $R$ and right vector $h$, conjugate both $K,H$ by $\diag(h)$ and divide by $R$. The same algebra gives the log loss relative to $R$. The transformed $H$ may have row sums above one, so the transformed scores are survival-weighted quantities.

\noindent\textit{A closed supply of constructors.} 
Track physical carriers of the ability to build the next testing and transfer apparatus, including dormant templates, interchangeable tools and active products in assembly. Consider a set $S$ of these carrier types. Suppose every allowed event making any member of $S$ requires a surviving member as input and no supply imports such a member. In Petri net terminology this is a siphon \citep{orgSiphon,citeAuto}. It is a property of the specified event graph. An independent synthesis route from raw feed invalidates it. A switch that shuts down a function while leaving its intact template available need never empty the set.

\begin{prop}[When an extra constraint is physical]\label{loc:core-start-1370}\label{d:cut}
Assume the challenge requires a member of $S$. Emptying $S$ makes the challenge impossible at all subsequent dates. For a finite-state model, let $U$ be the set of starts with a funded successful intervention path before the deadline. The exact support of capability is $U$ and the reliability region is $\{A\one\ge c_0\}$. Avoiding empty $S$ is sufficient for structural capability precisely when every allowed nonempty state lies in $U$. For a stochastic service block whose maximal root requires visiting the empty set or a state beyond the reliability boundary, continuous readiness has a strictly positive exponential cost if and only if no equally good block can be reached and retained entirely within the readiness region.
\end{prop}
\begin{proof}\label{loc:core-start-1373}
After the first emptying, a first reappearance would violate the input condition. For finite event and clock states, trace backwards from successful assay terminals using positive physical transitions, including only allowed choices. This constructs $U$ for the installed protocol. A positive contribution to $A\one$ is equivalent to such a path. Apply Proposition~\ref{d:prop:unused} to the resulting set. With a continuous clock the support test has to use positive path measure, including the time window.
\end{proof}
A surviving constructor with no fuel at the first compulsory debit shows why the carrier test alone need not suffice. Conversely, a redundant maker on a paid independent route can render the chosen set inessential. The property is meaningful only after all routes have been checked.
\subsection{Path and flow calculations}\label{d:S:flow}
The finite graph calculation in Section~\ref{sec:principle} can be understood as a change of path probabilities. With no extra weighting ($V=0$), the cost is the negative log probability of meeting the service, readiness and change requirements together. It is measured in nats, with no universal conversion to joules. For a normalised law $P$ of all attempts including failures, event $E$ and bounded path weight $V$,
\begin{equation}\label{d:vari}
 -\log\E_P[\one_E e^{V}]=
 \inf_{\mu(E)=1}\{\KL(\mu\Vert P)-\E_\mu V\}.
\end{equation}
Here $\KL$ denotes relative entropy. Evaluate the objective at the normalised restriction proportional to $\one_E e^V\,dP$. The difference at any other law is its relative entropy to that restriction. Zero mass gives infinity. This standard variational identity applies with interactions, leakage, nonlinear rules and histories. The optimising law serves only to evaluate the probability. It gives the physical system no advance information. Without inputs fixing $P$ and $E$, \eqref{d:vari} predicts no scale, conservation law or work identity.

Theorem~\ref{paths} gives the corresponding count formula. For a fixed start take entry mass one, terminal weight one and a singleton target for the mean mark. Stop in the last component of positive mass with the endpoint free. Extending the walk there realises each residue, so only reachability along a single ordered chain remains. The common irreducible calculation follows by normalising the tilted rows with their positive eigenvector.

\subsection{Checks of the finite kernels}
For comparison with \eqref{d:sparse}, let a successful isolated request require $d$ quiet steps of recovery. The transition matrix has $d+1$ states, indexed by time left to recovery. For independent request probability $p$ its leading root solves $(\lambda-1+p)\lambda^d=p(1-p)^d$. Table~\ref{d:tab:sparse} shows the approach to the second-order coefficient. There is no sampling error in this calculation.

\begin{table}[htbp]
\caption{Scaled loss $-\log(\lambda)/p^2$ from finite transition matrices. The rightmost column is the limit as $p$ decreases to zero.}\label{d:tab:sparse}
\centering
\begin{tabular}{@{}rrrrrr@{}}
\hline
$d$&$.03$&$.01$&$.003$&$.001$&Limit\\
\hline
1 & 0.972124 & 0.990245 & 0.997022 & 0.999002 & 1\\
3 & 2.692213 & 2.886458 & 2.964605 & 2.988068 & 3\\
5 & 4.173966 & 4.679329 & 4.897818 & 4.965319 & 5\\
10 & 7.143255 & 8.769088 & 9.587263 & 9.857569 & 10\\
\hline
\end{tabular}
\end{table}

For the reliability calculation the future horizon is $\lfloor B^2/5\rfloor$. The deterministic comparisons use $\theta=.50,.70,.80,.90,.94$ and capacities from 20 to 1,280, doubling each time. The continuum probability from full stock is $.94930536$. For a target $10^{-8}$ below this probability, multiplying the scaled loss by that distance gives $.903376156864$, compared with the limiting value $.903376146583$. They agree to six decimal places after rounding. The comparison uses the inverse of the limiting probability function. It does not assert such accuracy for a store of fixed size.

An additional check uses two independent fair uses $Y_1,Y_2$ with unit widths and centred mark $Y_1+Y_2+\epsilon$, where $\epsilon$ is an independent fair sign. For a scaled weight $z$ let $r_B(z)$ be the largest eigenvalue of the symmetric tridiagonal matrix with adjacent entries $1/2$ and only one nonzero diagonal entry, $e^{-z/B}/2$ at zero. The finite objective is $B^2\log[r_B(z)^2\cosh(z/B)]$. Table~\ref{d:tab:residual} compares the weight found by numerical search with the stationary solution. For the latter put $r_B=\cos k$. The positive vector with coordinate $\sin((B+1-i)k)$ at $i=0,\ldots,B$ solves the interior and far boundary equations. At zero this gives
\[
 e^{-z/B}=\frac{\sin((B+2)k)}{\sin((B+1)k)},\qquad 0<k<\frac{\pi}{B+2}.
\]
Differentiate the objective along this curve and solve for its stationary point. The sine ratio decreases strictly because $u\cot u$ decreases on $(0,\pi)$. The log root is convex in $z$ by applying H\"older's inequality to the sum of all length-$n$ path weights, dividing its logarithm by $n$ and passing to the limit. The log cosh term gives strict convexity. At zero the derivative is negative by the strictly decreasing diagonal entry and positive Perron vector. At large positive $z$ the root stays bounded away from zero by the two-step path across an edge, while the log cosh term diverges. Hence the positive stationary solution is the unique minimum.

 For the limiting calculation normalise $\sin(k(1-x))$ to unit squared integral over $0<x<1$ and let $T$ be its squared value at zero. Solve $-k\cot k=z=T$ for $\pi/2<k<\pi$. The boundary calculation gives the integral of the squared derivative of the normalised function plus $T^2/2$. The pressure calculation gives $k^2-z^2/2$. Both evaluate to $3.65579863669$. The independent mark noise thus leaves a finite interior optimum.

\begin{table}[htbp]
\caption{Finite estimates for two resources with independent noise in the mark. Both weights give the same displayed loss. The limit uses the continuous boundary integrals.}\label{d:tab:residual}
\centering
\begin{tabular}{@{}rrrr@{}}
\hline
$B$&Search estimate&Stationary weight&Scaled loss\\
\hline
16 & 1.130006 & 1.130006 & 3.063324\\
32 & 1.178039 & 1.178040 & 3.337933\\
64 & 1.204294 & 1.204295 & 3.490874\\
128 & 1.218054 & 1.218052 & 3.571756\\
256 & 1.225100 & 1.225097 & 3.613371\\
512 & 1.228666 & 1.228663 & 3.634482\\
1024 & 1.230456 & 1.230457 & 3.645114\\
Limit & \multicolumn{2}{c}{1.232259} & 3.655799\\
\hline
\end{tabular}
\end{table}
\section{Uniform storage bounds and costly alternatives}\label{d:S:bounds}
The proof of Theorem~\ref{main} treats the marked and unmarked problems together. We give the specialisation to an unmarked box, a direct spill estimate, the scope of the comparison with alternative actions and independent checks of the interval calculation.

We use the finite irreducible reference graph of Section~\ref{sec:data}. Each successful edge $e:i\to j$ has weight $p_e$, net use $Y_e$ (positive for a debit) and an ordered list of bounded substeps with absolute transfer at most $K$. Write $R$ for the unrestricted Perron root, $h$ for its positive right vector, and $z$ for a mode with inherited stores labelled. Unless otherwise stated, use
\begin{equation}\label{d:eq:shadow}
 q_e=p_e h_j/(Rh_i),\qquad
 \Pr(F_n)=R^n\,\E_q[\one_{F_n}h_{i_0}/h_{i_n}].
\end{equation}
For a prescribed current, replace the weights by $p_e\exp(t\tr J_e)$ at a finite price vector $t$. Write $g(t)$ for the log root, $r=\nabla g(t)$ and $H=J-r$. The replacement test compares each outgoing maximum prefix debit with the shortest available load along carried paths, measured from a new load. The drift test requires mean use at most zero on each inherited label, in the stationary law of the lift with transition weights $q_e$. For rational packets, once the replacement test passes, the remaining routes form an additive system on the lift. The stationary edge frequencies attain the unconstrained variational bound precisely when all these means pass, by Theorem~\ref{d:th:balance}. Labelling from a fixed start is unique, so this check needs no extra observations.

\subsection{The box without a current constraint}\label{d:sec:proofnew}
Let $W$ be Brownian motion with covariance rate $S$ on the critical coordinates. Set $V=\ran S$ and write $\dlt_0(W)$ for the process reflected at zero in each coordinate. Write $s(T)$ for the probability of staying below the unit ceiling from zero through $T$, and $\chi=\sup_{T>0}[-\log s(T)]/T$. Touching the upper wall without crossing before $T$ has probability zero by immediate crossing at a hit and continuity of each nondegenerate endpoint law. Our target for each $\delta>0$ is
\begin{equation}\label{d:eq:uniform}
     R^{-n}\Pr(F_n)\ge C_\delta^{-1}\exp\{-(\chi+\delta)n/B^2\}
\end{equation}
from full stock for all $n$ and sufficiently large $B$, with $C_\delta$ independent of both.

\begin{lem}[Confinement without repeated free refills]\label{loc:core-start-1450}\label{d:lem:confine}
Let $J_0$ be the union of supports of nonnegative vectors in $V^\perp$ and $J_1=J_0^c$. Leave $J_0$ unreflected with arbitrary starts in $[0,1]$ and require them to stay there. Reflect $J_1$ from zero as before. The supremal survival $a(T)$ over these starts has exponent $\chi$.
\end{lem}
\begin{proof}\label{loc:core-start-1453}
This is Lemma~\ref{force} with no marks, a box and $E=V$. We give a direct argument for this case. Monotonicity gives $a\le s$. Both are submultiplicative with finite exponents by an interior tube. Sum the nonnegative witnesses to get $w$ positive on $J_0$. With regulators $l$ we have $w\tr l=w\tr\dlt_0(W)\le\sum w_i$ on survival. For any $\epsilon>0$ at most
$\sum_{i\in J_0}\lceil\sum_j w_j/(\epsilon w_i)\rceil$
blocks can gain more than $\epsilon$ regulator in any such coordinate. In each other block omit these increments and shift those starts up by $\epsilon$ in a box of width $1+\epsilon$. Starting $J_1$ afresh at zero only helps. Sum over the polynomially many exceptional sets among $N$ blocks of length $T$. For a fixed set, each required good block has conditional probability at most $a(T/(1+\epsilon)^2)$ by scaling. Send $N$, then $T$ to infinity and $\epsilon$ to zero. This proves the reverse exponent inequality, including empty $J_0$.
\end{proof}

\begin{lem}[Uniform return construction]\label{loc:core-start-1459}\label{d:lem:returnbox}
Under H1--H4, if both \eqref{eq:cut} and \eqref{eq:line} hold, the lower bound in \eqref{d:eq:uniform} holds for every $\delta>0$. With no critical lines take $\chi=0$.
\end{lem}
\begin{proof}\label{loc:core-start-1462}
The replacement test protects the newly supplied routes by Lemma~\ref{lem:port}. Inherited routes have bounded drawdown, strict surplus or critical fluctuations. With no critical lines the bounded routes pass at large $B$, and the surplus bound in Theorem~\ref{th:inherit} suffices since $e^{-cB}=o(B^{-2})$ for $c>0$. Otherwise use Lemma~\ref{linear} and the block construction in the proof of Theorem~\ref{main}. Set the mark space to zero, $G=[0,1]^d$, $I=J_0$ and $F=J_1$. There is no residual price to optimise. To obtain a uniform bound, take $b=1-12\epsilon>0$ and an unreflected start on $J_0$ attaining at least half the supremum at width $b$. Shift it up by $6\epsilon$ to $y$. Open the strip to $(5\epsilon,1-5\epsilon)$, with ceiling $b+\epsilon$ on $J_1$. The invariance principle gives mass at least $a(T/b^2)/3$ on $\lfloor TB^2\rfloor$ steps at fixed $T$ for large $B$. Starts within $\epsilon$ in the projected support about $y$ and reflected deficits at most $\epsilon$ fit the margins. The full stock dominates this fictitious initial condition.

Return in $\lfloor B^2\rfloor$ more steps. Lift the difference from the endpoint adjusted by the Poisson potential back to $y$ by a fixed right inverse on the projection of $V$ onto $J_0$. Add enough of the displacement zero on $J_0$ and negative on $J_1$ to move the latter by less than $-2$ when present. The chords have bounded length. A finite cover by tubes gives a common return probability $c_\epsilon>0$, independent of $T$, for large $B$. Carry the original Poisson endpoint difference throughout on $J_0$ so no error accumulates. The probability that any surplus line fails or misses its return bound is $o(1)$ at fixed $T$. Subtracting this error requires no independence. The joint mass per block is at least $c_\epsilon a(T/b^2)/4$. Choose $\epsilon$ small and then $T$ large using Lemma~\ref{d:lem:confine}. Rounding the number of blocks up costs one bounded factor, and \eqref{d:eq:shadow} another. This proves the uniform bound without resetting stock.
\end{proof}

\subsection{Alternative operations}\label{d:S:alternatives}
Here $\Lambda_B$ allows any permitted causal choices, and the reference is available until shortage. For a complete causal plan $a$ at mode $i$ with edge masses $p_e(a)$, define
\begin{equation}\label{d:eq:rent}
 b_i(a)=\sum_{e:i\to j}p_e(a)h_j/(Rh_i).
\end{equation}
We assume a public sufficient mode or a rowwise bound for every allowed plan in the hidden model. A lower bound always requires a realisable policy. The reference has $b_i=1$ and alternatives have $b_i\le1$. Induction bounds the $h$-weighted mass at step $n$ by $R^nh_{i_0}$. In the proof $\psi(s)$ denotes the log Perron root of the labelled transition matrix weighted by $\exp(sY_a)$ on label $a$, and $f_s$ is its positive right vector at argument $-s$.
\begin{thm}[Cost of a missed route]\label{loc:core-start-1474}\label{d:th:deviate}
Suppose every departure from the reference law, including a forced substitution, loses at least $\eta>0$ of normalised continuation weight at the point it is chosen. Identical transitions with identical resource effects count as the same law. More precisely, the normalised physical experiment can be coupled to an ideal $q$-word up to a first deviation. A deviation is an adapted choice before drawing a new event or at a resolved within-event branch after a common prefix. It kills at least $\eta$ of conditional normalised mass and all later normalised steps are substochastic. An unmet reference debit forces such a deviation or death. This holds for a strict row gap in \eqref{d:eq:rent} at decision states, or a gap at individual affected branches after normalisation by their remaining reference values. For the positive-mean obstruction require in addition that all substitutions keep the carried label defined in the same finite labelled mode space with uniformly bounded gains on that line, or satisfy the common exponential potential inequality in the proof. Then
\begin{enumerate}
\item[\textup{(i)}] The replacement and drift tests are necessary and sufficient for approaching $R$ even over all such causal substitutions, provided the reference operation up to shortage is available.
\item[\textup{(ii)}] The finite threshold for routes of bounded drawdown and the logarithmic slope for strict surplus are unchanged. In the critical case the optimal loss has order $B^{-2}$ with positive finite bounds. Uniform finite-time bounds hold with the same order. No universal equality of critical coefficients is implied for general substitutions.
\item[\textup{(iii)}] If some report-distinguishing operation is the only means of attaining the reference row on a recurrent set, and avoiding it there incurs the stated gap, suppressing it everywhere costs a strict factor. When the unrestricted factor is approachable, long successes near that factor cannot have vanishing frequency of that operation.
\end{enumerate}
\end{thm}
\begin{proof}\label{loc:core-start-1482}
Normalise by $h$ and $R$ as in \eqref{d:eq:shadow}, assigning any missing mass to a cemetery state. For any block, if reference failure from full has probability at least $a$ uniformly over starting modes, the actual normalised mass after the block is at most $1-\eta a$. Generate an independent continuation of the reference random variables after first deviation. On each reference path that would fail, deviation or death must occur by then. The probability of a first discrepancy in the shared experiment is at least $a$. Killing at that stopping surface costs at least $\eta$ times its probability. This argument uses the marginal first-discrepancy law, with no conditioning of the controller on a future failure.

For a failed shortest-path test use the fixed block that forces a missed withdrawal after a replacement. For strictly positive mean use, at capacity $B$ a single block of order $B$ only gives a gap of order $1/B$ if one allows an arbitrary rebuild for one fixed penalty. Here we use the additional hypothesis on carried labels and bounded gain, allowing changed mode probabilities and uses. In particular, a single substitution cannot refill a store of arbitrary capacity for a fixed price. More generally, it suffices to have a common exponential potential satisfying the following condition. For a positive-mean line, use the right vector $f_s$ of the tilt at $-s$, normalised continuously from $f_0=\one$. On normalised reference rows
\[
 \E[ e^{-sY_a}f_s(z')\mid z]=e^{\psi(-s)} f_s(z).
\]
On a substituted row the expected potential ratio is at most $(1-\eta)e^{sK'}\max f_s/\min f_s$ for uniformly bounded net gain $K'$. For a within-word replacement, condition on the past to the first chosen departure and cancel the common prefix. Compare that upper bound to the potential of the \emph{unclipped} reference remainder, bounded below by $e^{-sK}\min f_s/\max f_s$. Since $f_s\to\one$, these separate uniformly for small $s>0$, even for infinitely many possible prefixes. Randomisation preserves the comparison. On unchanged branches clipping can only reduce the potential $e^{s x_a} f_s(z)$ at the next carried stock. Integrating gives a per-row factor at most $e^{\psi(-s)}<1$. Iteration costs at most a fixed initial $e^{sB}$ times the vector ratio and proves a uniform strict gap for the asymptotic factor.

In the surplus case apply the discrepancy bound to the $\lceil cB\rceil$ block. Multiplication by $\eta$ leaves the logarithmic slope unchanged. At criticality use a fixed $T$ block scaled by $B^2$ with Brownian survival strictly below one. The hard requirement supplies the other bound in each case. The finite-threshold conclusion follows by executing the reference. For the last assertion irreducibility gives probability at least $a_0>0$ to visit the required decision and invoke the operation within a fixed number $m$ of steps. For a policy suppressing it, use the discrepancy estimate. More generally weight an invocation by $z_0\in(0,1)$, equivalently killing that mass with probability $1-z_0$ when it would be used. The block upper factor is at most $1-a_0\min(\eta,1-z_0)$. For at most $\epsilon n$ invocations, removing this weight costs a factor of at most $z_0^{-\epsilon n}$. For small positive $\epsilon$ this still gives a strict loss. Comparing with the achieved rate proves the frequency assertion.
\end{proof}

\noindent\textit{Scope of the bounded-transfer hypothesis.} 
The additional condition in the positive-mean part is essential. For example a device that spends one unit per step and can at any step replace a whole $B$-unit store with probability $1/2$ can pay this penalty once every $B$ steps and approach factor one. It receives a stock-dependent endowment. Such a device requires its own charging time, power and source. An equally good action that changes routing at zero loss can also alter the tests. In a tie, optimise over the actual feasible plans. The per-reference test remains sufficient, but a failed test on one reference cannot exclude another. If all variants share the same port dynamics and weights, the test is identical.

\subsection{A direct interval argument for an imposed current}\label{singlecheck}
Take one critical reserve with variance $\sigma^2>0$. Its cross-covariance with the centred marks $H$ is the row $c\tr$, the marks have covariance $V$ restricted to its range, and $\rho^2=c\tr V^{-1}c/\sigma^2$, with zero for empty mark space. Let $(X,Z)$ be their joint Brownian limit. For interval width $w>0$ and use drift $m$, write $\psi_w(m)$ for the decay rate with reflection at zero and killing at $w$. Lemma~\ref{lem:robin} gives
\begin{equation}\label{d:eq:robin}
 \psi_w(m)=m^2/(2\sigma^2)+\sigma^2\lambda(mw/\sigma^2)/(2w^2).
\end{equation}
Here $\lambda(b)$ is the first eigenvalue of $-u''$ on $[0,1]$ with $u'(0)=bu(0)$ and $u(1)=0$. Write $\mathcal K(\rho^2)$ for the supremum of $\lambda(b)-(\rho^{-2}-1)b^2$ over $b\ge0$, interpreting the endpoints as $\pi^2/4$ at zero and $\pi^2$ at one. For $0<\rho^2<1$ the quadratic penalty forces a finite maximiser. At $\rho^2=1$ the maximum is attained only on the extended interval including $b=\infty$, since the first wave number is strictly below $\pi$ for finite $b$ and increases to $\pi$. The proof of Theorem~\ref{th:current} gives the lower bound on the loss from exponential weights. We give a second way to attain it without invoking the joint minimax construction. The desired upper bound on the loss coefficient is
\begin{equation}\label{d:eq:robinopt}
 \sup_z\{\psi_1(c\tr z)-z\tr Vz/2\}=\sigma^2\mathcal K(\rho^2)/2.
\end{equation}
Theorem~\ref{th:current} establishes this coefficient for a general joint covariance. For an independent proof on the interval, take blocks of $\lfloor TB^2\rfloor$ steps. With $0<\epsilon<1/8$ and $\rho^2<1$, use reflected deficit from $\epsilon B$, below $wB=(1-\epsilon)B$ and ending below $\epsilon B/2$. This covers all smaller starts and bounded prefix errors. Strict surplus lines must survive and return below $B/3$ from nominal $B/3$, a restriction of cost $o(1)$ in probability at fixed $T$. Prefix and circuit bounds cover the other lines.

Let $K_{B,i}(z)$ be the log $q$-mass of this event from labelled mode $i$ weighted by $\exp(z\tr\sum H/B)$. The joint invariance principle gives convergence to the Brownian log mass uniformly on compact price sets. There are no boundary atoms at these levels, and the martingale increments give uniform exponential moments. By convexity, common slope bounds on smaller cubes turn pointwise convergence into local uniform convergence. The same convexity argument and the leading interval eigenfunction give the subsequent limit per unit $T$ as $z\tr Vz/2-\psi_w(c\tr z)$. Since $V-cc\tr/\sigma^2$ is positive definite on the retained mark space and $\lambda\le\pi^2$ by a sine test, this function is coercive. Choose a ball whose boundary values exceed its value at zero. For large $T$ and then large $B$, minimisers of every $K_{B,i}$ are interior to that ball. Their minima divided by $T$ converge in this approximation order to the limiting minimum.

At each start normalise the weighted restriction at its minimiser. The zero gradient makes the centred mark sum and log weight bounded martingale differences at fixed $B,T$. Their averages tend to zero by the bounded-difference inequality. Thus every fixed tolerance holds on a fraction tending to one, and undoing the weights costs at most $-\min_i\inf_z K_{B,i}(z)$ per block up to sublinear terms. A complete final block restricted to the required prefix changes the sums by a bounded amount at fixed $B,T$. Undoing the original tilt gives \eqref{d:eq:robinopt} divided by $w^2$ by rescaling $z$. Let $w\uparrow1$. This change of measure is for the proof only.

At $\rho^2=1$ the sums of $Y-c\tr V^{-1}H$ are bounded endpoint differences. Start an auxiliary deficit process at $B/2$ without reflection. Require it to stay inside $(\epsilon B,(1-\epsilon)B)$ and return to $(.4B,.6B)$. Its cumulative use is bounded at fixed $B$, so the predicted component meets every positive tolerance asymptotically. The other mark directions can be chosen independent of the limiting use in the Gaussian law. The weighted Brownian rate is their positive definite quadratic form minus $\pi^2\sigma^2/[2(1-2\epsilon)^2]$ by the Dirichlet expansion, uniformly over the compact interior return starts. Convergence for moving starts follows by subsequences and absence of boundary atoms. The preceding minimisation applies at the inherited position since only finitely many word subsets arise at fixed block length. With no remaining directions there is no minimisation. Letting $\epsilon\downarrow0$ gives $\pi^2\sigma^2/2$.
\subsection{Remote depletion and reassignment}
Consider a driven transport mechanism with two insulated sockets. The old support supplies a timed test while a second coupling is aligned. A delivered load must reach the outlet through the selected coupling before a catch closes. A simultaneously paid stroke delivers $Y=-1$ (one stored packet) or requires $Y=1$. At an actual change a mechanical switch swaps the leads carrying the reservoirs to the next two positions. Only one operation per deadline is possible. Store ignition, transport, latch and read work are counted in local work, with no free access to the load. First-contact clocks or a mechanical cam can select a route. In both cases the stock follows the lead rather than the name of the socket.

If socket 1 always spends one and socket 2 always recharges one, with both operations necessary, let a successful change swap the leads independently with probability $p$. Give all surviving events the same service factor $r$ before funding (for example an independent seal hazard). Recharge comes from the incident stroke, depletion from the outgoing one. A fixed direction test can be implemented by the paid irreversible latch of the actuator, independently of the swap clock. Erasing a required future power source while keeping present support stops renewal. These tests are on an existing pair of contacts. To account for entry, we require the two specified seats and both conducting leads to form in independent races against washout. The entry mass is the product of their first-event probabilities. An unseated device is retained as a separate outcome.

At $p=0$ one of the inherited stocks is exhausted in at most $B$ periods. At $p=1$ the expenditure alternates deterministically and a single loaded packet per socket suffices. For $0<p<1$ each label has mean zero and the two uses are opposite. Their autocorrelation at lag $j$ is $(1-2p)^j$ by conditioning on each exchange. Thus $W=(X,-X)$ with variance rate $v=(1-p)/p$ for $X$. The reflected event is exactly that the range of $X$ stays below one. Confinement to $[-1/2,1/2]$ suffices. Conversely any interval of width one containing zero lies in one from a finite mesh of width $1+2\epsilon$. The killed heat equation in a fixed interval of width $d$ has leading eigenvalue $v\pi^2/(2d^2)$, from the sine functions with zeros at both endpoints. The finite union bound and $\epsilon\downarrow0$ give
\begin{equation}\label{d:eq:opp}
    \lim_{B\to\infty} B^2\log(r/\Lambda_B)
          =\frac{\pi^2}{2}\frac{1-p}{p}.
\end{equation}
At $p=1/2$, except for the first step, a labelled stock follows an ordinary symmetric walk. At fixed integer $B$ the two stores survive exactly while its range is at most $B$. The walk must stay in one of $B+1$ intervals of $B+1$ consecutive integers containing zero. On such an interval the substochastic matrix has entries $1/2$ at neighbours. The positive sine vector with fictitious boundary zeros gives root $\cos(\pi/(B+2))$. At least one such interval contains both zero and the first step when $B\ge1$. This gives the exact factor and independently checks the singular-covariance constant in \eqref{d:eq:opp}. An analysis using either label alone would miss a factor of four.

\noindent\textit{Selective destruction with positive average input.} 
Keep one passing carried line. A second channel spends one on each service and receives two with probability $.9$ after service, none otherwise. Independently, with probability $\delta$, a release discards the residual stock at the end of the step and replaces it with a paid load of one unit. With no releases a surplus store approaches unrestricted service. A release followed by an ordinary no-receipt step and then another compulsory withdrawal forces loss. Disjoint triples give
\[
  \Lambda_B/r\le[1-.1\delta(1-\delta)]^{1/3}\quad (0<\delta<1)
\]
for every capacity. If a freshly supplied line must pass through a compulsory two-unit recharge whenever it is down to one, one has changed the guard law. For an example with intact routing let an independent mechanical stage force a deposit of two on every step that could otherwise take a second packet without an intervening deposit. Formally let a dry nonrelease edge enter a distinct mode in which the next withdrawal would precede the recharge. This still fails. Move that recharge to \emph{before} the next withdrawal, and require in that mode two units before any debit with probability one. Set the lower stock bound to one in the ordinary mode and to zero in the special mode. Every incoming and outgoing guard now preserves those lower bounds with $B\ge 3$ (return to ordinary after recharge, and after release to load one). Production comes from the earlier stroke and is unavailable for any earlier decision. This pair distinguishes timing from average energy.

\subsection{Independent verification at balance}
Consider a scalar line with equally likely unit uses and receipts, at reference mass $r$. Starting from full stock, the deficit chain on $\{0,\ldots,B\}$ reflects an attempted negative value to zero and is killed on crossing $B$. Its interior eigenvector $f_j=\cos(t(j+1/2))$ satisfies the fictitious boundary values $f_{-1}=f_0$, $f_{B+1}=0$ at $t=\pi/(2B+3)$. Hence $\Lambda_B/r=\cos(\pi/(2B+3))$ since $f$ is positive. Consequently $B^2\log(r/\Lambda_B)\to\pi^2/8$. Holding with probability $1-2d$ and moving either way with probability $d$ replaces the factor by $1-2d+2d\cos t$. The coefficient is then $\pi^2(2d)/8$. These independent diagonalisations use neither invariance principles nor diffusion fitting.

The variance formula for the limiting coefficient also applies to the opposed strokes in Section~\ref{sec:worknew}. Fix a nonzero dimensionless forcing $A$ and temperature $T$. The strokes have work $\pm\kbt A$, where $k_{\rm B}$ is Boltzmann’s constant. At critical feed the two possible net uses are $\kbt A(\pm1-\tanh(A/2))$, with mean zero. These increments have unequal magnitudes, so the exact cosine formula for symmetric unit steps does not apply. With the opposed-stroke probabilities in Section~\ref{phys:finitework} their variance is $\sigma_W^2=(\kbt A)^2/\cosh^2(A/2)$. The limiting loss coefficient is $\pi^2\sigma_W^2/8$ by \eqref{phys:worklimit}. The supply approaches zero at quadratic order even though individual strokes are linear in the force. If instead a faulty valve discards all the work at each closure, a single net withdrawal larger than the new load forces a uniform gap, by the same path test. A strictly positive average drive cannot substitute for access to work at the instant of use.

\subsection{An independent discrete proof of the current penalty}\label{d:sec:robincheck}
We check the \emph{whole} interpolation $\mathcal K(\rho^2)$ without any diffusion limit. Consider a one-port device at balance. Conditional on the common service factor $R$, the delivered stroke consumes $Y=1$ or supplies $Y=-1$ with equal probability. Two types of stroke terminate in restored operation. One replaces the bearing and restores its instrument. The other leaves the bearing in place. Put $J=1$ on the first type and zero on the second. Let $D=2J-1$, with $\Pr(D=1\mid Y=y)=(1+\rho y)/2$, $0\le\rho\le1$. For example choose two competing contacts by their normalised rates separately for each direction of a pressure stroke, with a fixed total rate and identical terminal exposure. The moving contact has compulsory displacement and fresh closing work from the drive. The debit $Y$ concerns a separate maintained reserve. Choose the release probabilities before the test. The requested current is $1/2$, and the variance and squared correlation for $Y,D$ are one and $\rho^2$.

Price by $e^{sD}$ and divide out $R$. In deficit order $0,\ldots,B$ the two off-diagonal entries and the only diagonal entry are
\[
 a=\tfrac12(\cosh s+\rho\sinh s),\qquad
 c=\tfrac12(\cosh s-\rho\sinh s),\qquad P_{00}=c .
\]
The right-going weight is $a$. The infeasible step at $B$ has no successor. For $0\le\rho<1$, the centred log factor equals the infimum over $s$ of the log root. The exponential bound gives one inequality. For the other, the minimum exists since $\sqrt{ac}$ diverges as $|s|\to\infty$ for $B\ge1$. At an interior minimising price the normalised finite chain has mean zero for $D$ by differentiation, hence the tolerated count has probability tending to one by the ergodic theorem. Undo the bounded-vector change and then shrink tolerance. Symmetrisation leaves off-diagonals $\sqrt{ac}$ and only diagonal $c$, so $s\ge0$ suffices by comparison with $-s$.

For $s\ge0$ the positive sine vector in reversed order gives root $2\sqrt{ac}\cos k$ with
\[
 \sin((B+2)k)=\sqrt{c/a}\sin((B+1)k),\qquad
 \pi/(2B+3)\le k\le \pi/(B+2).
\]
Indeed the two end equations are a zero at $B+1$ and the ghost value at $-1$ equal to $\sqrt{c/a}$ times the value at zero. The ratio of sines decreases from one to zero over the displayed interval by the addition formula. For $\rho=1$ the off-diagonal is $1/2$, and $c$ tends to zero as $s$ increases. The infimum root is $\cos(\pi/(B+2))$. Confinement with no reflection at zero realises it, since each surviving path in this smaller matrix has $|\sum D|=|\sum Y|\le B$. This proves the terminal value of the interpolation.

For $\rho<1$ we have $4ac=1+(1-\rho^2)\sinh^2s$. The lower bound from $k\le\pi/(B+2)$ and comparison with $s=0$ force a minimising $s=O(1/B)$. Along any subsequence with $Bs\to l$ the sine equation gives $Bk\to K$ with $-K\cot K=\rho l$. To see it, divide by $\sin((B+1)k)$, use $\cos k+\cot((B+1)k)\sin k=\sqrt{c/a}$ and then subtract one and multiply by $B$. The cotangent remains bounded. Expanding the log root gives
\[
 B^2\log(2\sqrt{ac}\cos k)\ \longrightarrow\
       \tfrac12\{(1-\rho^2)l^2-K^2\}.
\]
Test every fixed $l$ by $s=l/B$, and take a converging subsequence of minimisers for the reverse inequality. Minimising gives exactly $-\mathcal K(\rho^2)/2$, including the independent case by $l=0$. Thus the finite matrix, the two distinct limiting boundaries, and the full covariance prediction agree for a continuum of physical event laws.
Equivalently, symmetrise the tridiagonal matrix and use the leading principal determinants $d_0=1$, $d_1=L-c$, $d_{j+1}=Ld_j-acd_{j-1}$. Setting $d_{B+1}=0$ gives the same sine condition, with $L$ the trial root and $a,c$ the off-diagonal weights.

\section{When storage is measured in joules}\label{sec:worknew}

We account separately for a reagent and the work required to produce it. We now take one accessible, permanently inherited line to store useful work. Write $B$ for its capacity in joules, $f$ for the signed amount supplied per demand and $W_e$ for the work taken by the local operation. A negative $W_e$ returns work. A negative $f$ imposes an additional withdrawal. On each supported edge the system executes the bounded list of transfers in order, with net withdrawal $W_e-f$. We hold the interior operation kernel fixed as $f$ varies and record exported excess separately. A receipt is credited only when it arrives, so a receipt after service cannot fund the start of that service.

\subsection{Which reverse experiment measures the feed?}
For a path event $E$ of positive probability under $P$,
\[
 \inf_{\nu(E)=1}\KL(\nu\Vert P)=-\log P(E).
\]
The objective equals the right side plus $\KL(\nu\Vert P(\cdot\mid E))$. It is infinite for singular $\nu$, as is the infimum for a null event. This explains a probability cost without specifying any physical realisation of the conditioned law. A thermodynamic comparison also requires a reverse protocol, the reversal of time-odd variables, and boundary ensembles \citep{physEntropy,physAbsolute,physTime}. An event excluded by a service rule may have an allowed reverse trajectory.

Resolve drives, retained memories, waste and the work of restoring the controller to its designated state. For every selected positive word $e$ from $i$ to $j$ match the exact reverse word $\bar e$ from $j$ to $i$ after relabelling reversed states. Use a bijection of the two selected positive supports, with both selected matrices finite and irreducible. The reverse selection keeps these paths even when they fail the forward test. Measure masses $p_e,p^\dagger_{\bar e}$ per attempt, retaining all missing mass as failure. The isothermal calibration is the independent physical hypothesis
\begin{equation}\label{eq:ldb}
 \log\frac{p_e}{p^\dagger_{\bar e}}
 =\beta W_e+\phi_i-\phi_j,\qquad
 \theta=\kbt>0,\qquad\beta=\theta^{-1}.
\end{equation}
The potential $\phi$ is dimensionless. This equation refers to the reference operation before clipping. For reciprocal transitions with this local balance, equal integrated escape rates on paired waiting intervals cancel the waiting factors, leaving a product of jump ratios. On taking logarithms, the work terms add and the potential differences telescope. For a merged outcome with positive forward and reverse masses $a=\sum a_l$, $d=\sum d_l$, direct substitution gives
\[
 \sum_l a_l\log(a_l/d_l)
 =a\log(a/d)+a\KL((a_l/a)_l\Vert(d_l/d)_l).
\]
The last term vanishes precisely for common ratios. In general the merged measurements lose that contribution. Decay of a repaired item need not undo the installation, displaced material, fuel consumption and waste export. The distinction between decay and microscopic reversal also enters entropy comparisons for replication \citep{physGrowth,physDecay}.

\begin{thm}[Supply, reversibility and storage]\label{loc:physics-work-25}\label{th:worknew}
Assume the operating and access hypotheses of Theorem~\ref{th:inherit} and let all other ports pass its tests. Assume the isothermal calibration~\eqref{eq:ldb}. Let $R^\dagger,q^\dagger,\pi^\dagger$ be the reverse analogues of \eqref{eq:shadow}, and put $\hat q_e=\pi^\dagger_j q^\dagger_{\bar e}/\pi^\dagger_i$. The minimum signed feed retaining $R$ in the supremum over finite capacities is
\begin{equation}\label{eq:worktest}
 \boxed{\displaystyle f_*=\sum_{i,e:o(e)=i}\pi_i q_e W_e
 =\theta\left[\log\frac{R}{R^\dagger}
 +\sum_{i,e:o(e)=i}\pi_i q_e\log\frac{q_e}{\hat q_e}\right].}
\end{equation}
For a nonnegative inlet take $\max(0,f_*)$. At $f=f_*$, if the only fluctuating critical line is this store, with positive long-run variance $\sigma_W^2$, then
\begin{equation}\label{phys:worklimit}
 \lim_{B\to\infty} B^2\log(R/\Lambda_B)=\pi^2\sigma_W^2/8 .
\end{equation}
Use fixed proportions for other capacities in their own units. A balanced work line of zero variance needs only bounded storage.

Suppose further that the successful graph and protocol are invariant under physical reversal. Near zero forcing $A$, require analytic edge probabilities on fixed support and $\beta W_e=A j_e$ up to a bounded state difference, with fixed $j_{\bar e}=-j_e$. At $A=0$ assume positive long-run variance $V_0$ of $j$ under the service-weighted law. Assume the isolated critical line hypothesis for every sufficiently small nonzero $A$. Then
\begin{equation}\label{eq:ratio}
 \boxed{\displaystyle
 \lim_{A\to0}\lim_{B\to\infty}
 \frac{B^2\log(R(A)/\Lambda_B(A,f_*(A)))}{\theta f_*(A)}
 =\frac{\pi^2}{4}.}
\end{equation}
\end{thm}
\begin{proof}\label{loc:physics-work-46}
The drift of the line is $\E_q W-f$, so Theorem~\ref{th:inherit} gives the threshold. For the forward and reverse right Perron vectors $h,h^\dagger$, the respective normalised probabilities are
\[
 q_e=\frac{p_eh_j}{Rh_i},\qquad
 q^\dagger_{\bar e}=\frac{p^\dagger_{\bar e}h^\dagger_i}
 {R^\dagger h^\dagger_j}.
\]
Stationarity of $\pi^\dagger$ makes $\hat q$ stochastic. Thus
\[
 \log(q_e/\hat q_e)=W_e/\theta-\log(R/R^\dagger)+b_i-b_j,\qquad
 b_i=\phi_i+\log\pi^\dagger_i-\log h_i-\log h^\dagger_i .
\]
Stationary averaging cancels $b_i-b_j$. The resulting inequality
$f_*\ge\theta\log(R/R^\dagger)$ is sharp exactly when $q=\hat q$ row by row. For example one selected word in a single state with respective masses $0<r<s\le1$ has signed threshold $\theta\log(r/s)<0$ under this calibration.

Subtracting a constant feed leaves the covariance unchanged. A martingale increment of zero variance vanishes on every positive edge, so cumulative balanced use is a difference of two bounded state values. The difference over any subinterval is bounded by the same span. Adding twice the maximum total absolute transfer per word accounts for partial first and last words. This also covers all intervals starting after an overflow. Positive variance instead gives \eqref{phys:worklimit} by the single critical line case of Theorem~\ref{th:inherit}.

To calculate the response, write $K_A(t)_{ij}=\sum_{e:i\to j}p_e(A)e^{tj_e}$ and $g_A(t)=\log\rho(K_A(t))$, where $\rho$ denotes spectral radius. Absorb the state difference of the work into $\phi$. Equation~\eqref{eq:ldb} gives
\[
 K_A(t)_{ij}=e^{\phi_i-\phi_j}K_A(-A-t)_{\iota j,\iota i}
\]
for the physical state involution $\iota$ in the common protocol. Transposition, permutation and diagonal similarity preserve the root, so $g_A(t)=g_A(-A-t)$ \citep{physGC,physResponse}. The positive root is simple even for an irreducible periodic block. The analytic implicit function theorem applied to its characteristic equation gives local joint analyticity. For fixed $A$, conjugate by $h$, divide by $R$, and normalise the perturbed right vector to unit $\pi$-mean. Its first derivative $u$ at zero solves $(I-q)u=\E_q[j_e\mid i]-\E_q j_e$, by differentiating the eigenvector equation and then averaging. This also gives $g'_A(0)=\E_q j_e$. A second derivative and stationary averaging yield
\[
 g_A''(0)=\E_q[(j_e-\E_q j_e)^2+2(j_e-\E_q j_e)u(j)] .
\]
Here $j$ in $u(j)$ is the destination. The identity
$\E_q[(u(j)-u(i))^2]=2\E_q[u(i)(j_e-\E_q j_e)]$
follows by stationarity and the Poisson equation. Hence the display is the second moment of the centred increment with its potential difference. The sums of these increments form a martingale and the endpoint difference is bounded, so dividing the variance of the original sums by duration gives the same limit. Taylor expansion in $t$ at $0$ in $g_A(-A)=g_A(0)$ gives $g'_A(0)=A g_A''(0)/2+O(A^2)$ with a uniform remainder near the origin. Consequently
\[
 f_*=\theta\{A^2 V_0/2+O(A^3)\},\qquad
 \sigma_W^2=\theta^2 A^2\{V_0+O(A)\}.
\]
Both are positive for sufficiently small nonzero $A$. Applying \eqref{phys:worklimit} at each such force and only then taking $A\to0$ proves \eqref{eq:ratio}. This argument gives no uniform capacity schedule as forcing vanishes.
\end{proof}

\noindent\textit{Path classes and the choice of baseline.}
For forward and reversed path probabilities $P,Q$ expressed on the same coordinates, and a class $E$ with positive mass on both sides and matched support,
\[
 \E_P[\log(dP/dQ)\mid E]=\log[P(E)/Q(E)]
 +\KL(P(\cdot\mid E)\Vert Q(\cdot\mid E)).
\]
This is the trajectory-class identity \citep{physClass}, obtained by dividing the measures by their masses on $E$. Use full positive initial laws and the $n$-step selected class before imposing finite stock. The forward mass on a path equals its normalised Markov mass times $R^n h_{\rm start}/h_{\rm end}$ \citep{probTilt}. The reverse has the analogous factor. Dividing the log class ratio by $n$ therefore gives $\log(R/R^\dagger)$ in the limit. The bounded endpoint factors, divided by their means, transfer convergence in mean of bounded time averages under $q$ to the forward selected class. Such convergence follows from the same Poisson decomposition, whose martingale part has variance $O(n)$. Initial log ratios and potential differences are bounded. The left side divided by $n$ tends to $f_*/\theta$, giving precisely the entropy split in \eqref{eq:worktest}. The local proof above avoids a possible singular path comparison if an endpoint has zero reverse initial probability.

Equation~\eqref{phys:worklimit} concerns service without an additional current window. At an imposed current one must use the corresponding tilted baseline in \eqref{eq:current}. With the work line at balance under that law and all the interval hypotheses, the coefficient is $\sigma_W^2{\cal K}(\rho^2)/2$. Here $\rho^2=c\tr V^+c/\sigma_W^2$ is the explained fraction of long-run variance. This use of $\rho^2$ is distinct from the spectral radius and from the applied force. The unbiased contact example has signed withdrawal $Y$, change indicator $J$ and $\Pr(J=1\mid Y)=(1+\rho Y)/2$. There $\operatorname{Cov}(Y,J)=\rho/2$ and $\operatorname{Var}J=1/4$. The contact has a separate power source. Inferring a heat or work multiplier from the correlation would require additional measurements.

\subsection{An optimal bound at finite measured feed}\label{phys:finitework}
Assume the same selected chain in both directions, with an involution of its positive edges sending $i\to j$ to $j\to i$ on the \emph{same state labels}. This permits nonzero stationary currents. It is stronger than using an unchanged protocol with a nontrivial reversal of the state labels. Write $s=f_*/\theta>0$ and choose $a>0$ by
\[
 a\tanh(a/2)=s .
\]
The left-hand side increases continuously from zero to infinity. Thus the measured thermal mean determines $a$, which need not be the external force.

\begin{thm}[Sharp lower bound from the thermal mean]\label{loc:physics-work-98}\label{phys:finite}
Under these assumptions and the isolated work-line conditions of \eqref{phys:worklimit}, at the critical feed,
\[
 \lim_{B\to\infty}\frac{B^2\log(R/\Lambda_B)}{\theta f_*}
 \ \ge\ \frac{\pi^2}{4}\frac{a}{\sinh a}.
\]
Equality holds precisely when every positive edge has
$|\log(\pi_iq_e/(\pi_jq_{\bar e}))|=a$.
The bound is attained at every positive $s$ and every common success mass in $(0,1]$. There is no finite upper bound from $s$ alone.
\end{thm}

The hyperbolic variance inequality and its two-point extremiser are known from exchange fluctuation relations \citep{physExchange,physComment}. Discrete-time and periodic precision bounds distinguish the statistics of one period from those of many periods \citep{physDiscrete,physPeriodic}. The issue here is which current in the service-selected chain permits this comparison and how it affects payment from a finite reserve.

\begin{proof}\label{loc:physics-work-111}
Put $m_e=\pi_i q_e$, $S_e=\log(m_e/m_{\bar e})$. Here $R^\dagger=R$ and $\pi^\dagger=\pi$, so $S_e$ equals $W_e/\theta$ up to a state difference and has mean $s$. Solve $(I-q)u=\E_q[S_e\mid i]-s$. The right side has zero stationary mean, which is exactly the compatibility condition since the irreducible stochastic matrix has simple eigenvalue one. The current with this potential difference
\[
 U_e=S_e+u(j)-u(i)
\]
is still antisymmetric and has conditional mean $s$ in every row. As in the preceding proof, $\sigma_W^2/\theta^2=\E_m U^2-s^2$. The variance of the raw one-step work need not have this value.

Set $d=\tanh(a/2)$, $z_e=(m_e-m_{\bar e})/(m_e+m_{\bar e})$, and $w_e=(m_e+m_{\bar e})/2$. This last array is a probability law. Pairing opposite edges gives
\[
 s=\E_w[zU]=\E_w[zS],\qquad \E_m U^2=\E_w U^2.
\]
For $0\le y<1$ put
$F(y)=2\sum_{k\ge0}y^{k+1}/(2k+1)$.
The positive linear and quadratic terms make the function strictly increasing and strictly convex, since all higher powers are convex. Integrating the geometric series gives $F(z_e^2)=z_e S_e$. Hence
\[
 F(\E_w z^2)\le s=F(d^2),\qquad
 s^2\le\E_w z^2\,\E_w U^2\le d^2\E_w U^2.
\]
This yields $\sigma_W^2/\theta^2\ge s^2/\sinh^2(a/2)>0$. Multiplication by $\pi^2/(8s)$ and substitution of $s=a\tanh(a/2)$ give the asserted bound.

Equality requires $|S_e|=a$ on the positive support by strict convexity. Conversely, stationarity gives $\sum_{e:o(e)=i}q_e e^{-S_e}=1$ by summing the reversed incoming masses. When $|S_e|=a$, the probability of $+a$ is therefore $e^a/(1+e^a)$ in every row. In particular $u$ can be constant. Then $U=S=(a/d)z$, giving equality in both inequalities. Endpoint potentials can still change the magnitudes of the raw one-step work values.

In one state use opposed strokes with probabilities $r e^{\pm A/2}/(2\cosh(A/2))$, failure $1-r$, $j_e=\pm1$ and work $\pm\theta A$. The root is $r$ and the work moments are
\[
 f_*=\theta A\tanh(A/2),\qquad
 \sigma_W^2=(\theta A)^2/\cosh^2(A/2).
\]
Pay the stroke and then the feed. For $A\ne0$ the inner limit in \eqref{eq:ratio} equals $(\pi^2/4)A/\sinh A$. This realises equality at $A=a$ and rules out constancy away from equilibrium. Failure mass cancels in this particular normalisation. The same binary moments at a fixed tick count do not remove fluctuations in tick counts at a fixed laboratory time \citep{physPendulum}.

For $b>a$, give strokes of work $\pm\theta b$ a combined fraction $s/[b\tanh(b/2)]$ of the same selected mass, in the corresponding logistic proportions. Give the rest to a neutral self-reversed stroke. The mean is unchanged and the variance in thermal units is $s b/\tanh(b/2)-s^2$, which diverges as $b\to\infty$. Each individual experiment has bounded transfers.
\end{proof}

\subsection{Protocol and observation restrictions}\label{phys:odd}

A different reverse protocol can make the loss arbitrarily small at the same positive thermal mean. Give two forward strokes mass $r/2$ each and dimensionless work values $s\pm\epsilon$, with $0<\epsilon<s$. Give their reverses masses $(r/2)\exp(-s\mp\epsilon)$. Both rows admit completion by failure mass and satisfy \eqref{eq:ldb} with zero potential. The signed threshold is $\theta s$ and the thermal variance is $\epsilon^2$.

Even with one physical rule, an odd label can prevent the Poisson correction from being antisymmetric. Take $\theta=1$, states $+,-$ and
\[
 P=\mat{1-u&u\\v&1-v},\qquad 0<u<v<1.
\]
Send $(i,j)$ to $(-j,-i)$. In the forward labelling the reverse matrix is $P^\dagger_{ij}=P_{-i,-j}$. With zero potential, the work values on the loops are $\pm a$, $a=\log((1-u)/(1-v))$, and the crossings cost zero. For the stationary sign $X=\pm1$ the probabilities are $v/(u+v)$ and $u/(u+v)$. The work on each step equals $a$ times the average of consecutive signs, so its cumulative value differs from $a$ times the sum of starting signs by a bounded endpoint. After centring, the one-step conditional expectation of the sign is $1-u-v$ times the centred sign. Its lag-$k$ covariance is therefore $4uv(1-u-v)^k/(u+v)^2$. Since $|1-u-v|<1$, summing the two-sided covariance series gives
\[
 f_*=a\frac{v-u}{v+u},\qquad
 \sigma_W^2=\frac{4a^2uv(2-u-v)}{(u+v)^3}.
\]
Given $s>0$, set $a=s(1+\delta)/(1-\delta)$, $v=(e^a-1)/(e^a-\delta)$, $u=\delta v$, with $0<\delta<1$. Then $0<u<v<1$, $(1-u)/(1-v)=e^a$ and $f_*=s$. As $\delta\downarrow0$, $v\to1-e^{-s}>0$ and the positive variance tends to zero. Equation~\eqref{phys:worklimit} disproves a positive lower bound from the mean alone under this broader reversal convention. This family keeps $s$ fixed and does not challenge the analytic response limit.

Two further controls delineate the measurement. Take a symmetric nearest-neighbour walk on $-1,0,\ldots,B$ with a holding move replacing an outward step at either end. With a uniform stationary law and equal energies, each physical step has zero log ratio to its reverse. Stop scoring on first hitting $-1$. On $0,\ldots,B$ the positive vector $h_i=\sin((i+1)\pi/(2B+3))$ obeys the killed equation with $h_{-1}=0$, $h_{B+1}=h_B$ and root $\cos(\pi/(2B+3))$. Bounding $\one$ between positive multiples of $h$ gives scaled loss tending to $\pi^2/8$ with zero physical step heat. The fluctuating coordinate here has no work calibration.

Conversely, couple any record to an independent uniformly initialised three-state ring with clockwise and counterclockwise probabilities $p,1-p$ per operation, $0<p<1$. Summing over the ring returns the same law of all observed paths, also under interventions confined to the observed device. Its extra mean stationary log ratio $(2p-1)\log(p/(1-p))$ ranges from zero to arbitrarily large values. A driven realisation would require its own reservoir. Direct calorimetry could distinguish such devices.

To test Theorem~\ref{phys:finite}, resolve both local kernels including failures, verify reversal on their selected edges, calibrate the unclipped work and determine $f_*$ independently of the large-capacity run. We can then test long service at that feed over increasing capacities and check the equality criterion using stationary edge masses. If a purge instead reloads only $f$ after every service, a reachable first withdrawal after the purge can end service at any capacity if it exceeds $f$. From each mode a finite supported word reaches that obstruction. The minimum of the finitely many positive word probabilities under $q$ is positive, and iteration over their maximum length gives a strict exponential gap. If no reverse experiment is available, the direct workload test still applies.

\section{Substitutions that reduce continuation probability}\label{sec:alternatives}
When a withdrawal would exceed the available stock, a device may be able to continue by switching to another operation. To test a prescribed current, apply \eqref{d:eq:rent} to the tilted reference matrix. Let $R_t$ and $h_t$ be its Perron root and positive right eigenvector at tilt $t$, and let $o(e)$ and $j(e)$ be the source and target of edge $e$. For a causal plan $a$ at mode $i$, write $p_e(a)$ for the mass it assigns to a successful outcome with mark $J_e$. The normalised row value is
\begin{equation}\label{eq:rent}
 b_i(a;t)=\frac{1}{R_t h_t(i)}\sum_{e:o(e)=i}p_e(a)e^{t^{\mathsf T}J_e}h_t(j(e)).
\end{equation}
At $t=0$ this is $b_i(a)$ from \eqref{d:eq:rent}. The reference operation in H1 is implementable and has value one. For a publicly observed sufficient mode, the plan uses only information available at the time of the decision. In a hidden system a bound for every permissible plan in each row still gives an upper bound. An attainable lower bound requires a policy the device can execute.

For the following estimate, we allow a causal decision at the start of a row or after any common prefix of a reference event. Once it departs from the reference, the chosen branch must lose at least a fixed fraction $\eta>0$ of the remaining normalised conditional mass. All later normalised steps are substochastic. An unmet reference debit forces departure or loss. Theorem~\ref{d:th:deviate} proves the corresponding obstruction and surplus results, including the extra bounded-gain assumption needed in the positive-drift obstruction. For the sharper comparison in the critical regime, the branch inequality must hold after tilting to the prescribed current.

\begin{lem}[Bounded changes at positive loss]\label{loc:core-foundation-10}\label{lem:softlimit}
In the normalised experiment above, using the tilted weights $p_e e^{t^{\mathsf T} J_e}$ and their root and vector, allow the following deviations. A row draws the reference event unless a causal change is made. Until the first change within the row, it shares the normalised prefix probabilities of the reference. At that change the remaining normalised mass, relative to the conditional reference remainder, is at most $1-\eta$, uniformly over histories. A completed deviation leads to a state on the same finite lift. It cannot increase the carried critical stock by more than a fixed amount, even by replacing a store. All marks remain bounded. Stock on a reference step satisfies the actual prefix constraints. A shortage must result in loss or a change. These assumptions allow different mode transitions and choices at the time of a potential debit. They can be checked on the actual decision tree, including fallback. For several critical labels, we require the same gain bound on each consistent label.

Write $X$ for Brownian motion of the critical uses, $Z$ for the jointly limiting Brownian motion of $H$, both from the long-run covariance. For each fixed $T>0$, $z$ and block length $N=\lfloor TB^2\rfloor$, the upper limit of the total normalised mass surviving the block, additionally weighted by $\exp(z^{\mathsf T}\sum H/B)$, is at most
\begin{equation}\label{eq:softlimit}
 \E\left[e^{z^{\mathsf T} Z(T)}\,\Ind{\sup_{s\le T}\max_a \dlt_0(X)_a(s)<1}\right].
\end{equation}
The bound is uniform in starting history, including stocks and allowed causal choices. In the critical regime of Theorem~\ref{th:inherit}, with $t=z=0$, the coefficient in \eqref{eq:critical} remains exact for the best such alternatives, even with multiple singular critical lines, if the hard reference histories are available.
\end{lem}
\begin{proof}\label{loc:core-foundation-19}
Normalise each changed remainder of positive mass, retaining its mass as a path weight. At zero weight any allowed continuation suffices, including the reference clocks after a complete loss. At a changed prefix, complete a separate reference word under its conditional law. The common prefix followed by this completion has the original reference distribution given the past \emph{before the row}. The device cannot observe these auxiliary draws. Each row with a discrepancy costs a factor at most $1-\eta$. Conditioning on independent draws covers randomised choices, including choices at the start of a row. A forced loss receives weight zero.

Let $m$ count deviating rows in the block. Evaluated at the actual starting modes and potential successor modes, the reference increments adjusted by the Poisson potential are bounded martingale differences. The sums of their mark components differ from the actual sums of $H$ by at most $C(1+m)$, since a telescoping endpoint difference is broken at most $m$ times. On every interval the sum of the critical uses with their potential differences is at most $B+C(1+m)$ on surviving paths. This follows by summing the stock inequalities and retaining spill as a loss. Each changed row can supply at most the fixed extra amount, and the reference increments and the potentials are bounded. This one-sided estimate allows large losses of stock.

For fixed $z$, divide the sum of reference mark martingale increments by $B$. Its exponential moment at $z$ or $2z$ is at most $e^{C_z(T+1)}$ by the conditional bounded-difference estimate (integrate the tilted variance bound). On paths with $m>M$, $(1-\eta)^m e^{C|z|(1+m)/B}\le C_z(1-\eta/2)^M$ for sufficiently large $B$. Hence their total contribution vanishes uniformly as $M$ increases. On the remaining paths, revert to the reference after $M$ deviations. The constructions agree until the next attempted deviation. Dropping weights bounded by one and imposing only the interval bound gives an upper estimate.

Under the cap, the scaled predictable covariance still converges uniformly to the original linear function of time. For each conditional second moment $a(i)$ solve $(I-Q)u=a-\bar\pi^{\mathsf T} a$ on the lift. The sum of $a-\bar\pi^{\mathsf T} a$ is a bounded endpoint difference plus a martingale of bounded increments and at most $2M\|u\|_\infty$ error from changed successors. Dividing by $B^2$ gives uniform convergence in probability on this block by the martingale second-moment maximal inequality. Thus the same functional limit as Lemma~\ref{lem:limit} applies for any sequence of strategies. The interval upper bound is precisely a reflected ceiling from zero in the limit. The ceiling has zero boundary probability and the exponential is uniformly integrable by the second-moment bound. First let $B$ grow, then $M$ grow. This proves \eqref{eq:softlimit}. With $z=0$, iterate complete blocks as in Section~\ref{block-upper} and use the hard lower bound. A violation by the supremum would contradict this bound along a sequence approaching it.
\end{proof}

For a general region $G$ replace the indicator in \eqref{eq:softlimit} by the path constraint in \eqref{press} and require every surviving alternative to pass the same readiness test. Since the initial deficit is nonnegative, in each coordinate the sum of the reference uses with their potential differences over any interval is at most the final deficit plus $C(1+m)$. Taking the maximum over suffixes bounds the reflected reference path coordinatewise. After capping discrepancies at $M$ the scaled error tends to zero. Downward closure and the closed-set upper bound therefore give the same estimate, using the covariance and tail bounds just proved. The available reference histories supply the opposite bound on the loss. This extension requires the uniform branch loss at the specified tilt, including forced fallback.

\bookpart{renewal}{Rebuilding the means to change}
  {If a trial consumes the only instrument capable of testing a replacement, a successful transfer can be the last one.}
  {We track what the working system must protect during a trial, what it can learn from the observations it can afford and which resources are left after the transfer. Each test concerns the same physical individual. Sections~\ref{d:block:7}--\ref{d:block:9} connect the protection of a learned response to the physical cost of the next trial.}

\section{Physical continuity and the price of information}\label{d:block:3}
Which transitions succeed, and what marks do they carry? Short experiments can help answer both questions. We begin at the last point when the controller can still reverse its decision. The observations available there determine which alternatives can actually be distinguished. Expenditure up to that point determines which alternatives remain affordable.

In \emph{Constructive Rehearsal} (CR), the incumbent maintains service while the system prepares and tests a candidate. The trial informs the decision to accept or reject the candidate. Finding a suitable candidate does not establish that it has taken over the work. We record a change only after a completed transfer has the stipulated causal effect.

\subsection{The physical question and the observables}\label{d:sec:observ}

\noindent\textit{Following one individual.}
Choose a physical boundary. Specify the permitted exchanges, how to trace material across the boundary, the clock surfaces, the law of the external drive and the law governing reactions or contacts. Track the individual by a physical feature such as the persistence of a sealed wall. State the allowed repairs, suspended states and time of observation. In the two examples below the boundary follows either a wall with a replaceable internal tip or both members of an exchanging pair. In neither case can a different individual replace a failed one in a successful history.

Specify what the system must deliver by the deadline. Examples include an impulse against a load, a closed seal with replenished local support, or both work payments. Let $F_n$ denote the event that the individual maintains continuity and provides these services through demand $n$. For each history we record
\begin{enumerate}
\item[\textup{(i)}] present constitutive support, including protected suspension if specified,
\item[\textup{(ii)}] service up to the deadlines,
\item[\textup{(iii)}] operation of the means of change, and
\item[\textup{(iv)}] actual replacement or change with the capacity to act again.
\end{enumerate}
We can specify these records before observing any long history. A missed service ends $F_n$. It need not destroy the individual. A breach or other terminal loss takes the system into an absorbing physical state. Relative to the allowed inputs, irreversible loss means that no positive-probability return to the specified support remains. In a finite-state model this means that there is no such path in the allowed graph. Use a clock coordinate for a finite recovery window. An individual can remain supported after an irreplaceable device wears out. Resuming operation after protective suspension may take time. Suspension need not count as active service.

\noindent\textit{Independent physical challenge.} 
Apply a matched load with the candidate role disabled, holding inputs, timing and permitted bypasses fixed. A role is indispensable in this test if its deletion removes the required capability. For statistical roles, specify the required response probability before deletion and compare the two laws. A physical handoff changes which bearer the deletion test identifies as indispensable. A routing revision changes an operative setting while the members remain in place. Restoring an old setting after damage is reconstruction. Changing which mechanism or rule carries the role is revision. A transition can do both. A different command, a copied spare and an unused enabling signal do not establish a handoff.

Declare a family of subsequent challenges and a bounded intervention protocol before measuring readiness. For each state, determine whether the system can afford to change its service again in response to those challenges, and with what probability it can succeed. One can inspect the endpoint for an intact actuator, a usable record, paid access to the relevant channel and enough work and material to start the next protected trial. Use the law of the next demand to verify that these conditions suffice. Let $J$ mark a required change that reaches the selected endpoint. To distinguish readiness from later reuse, use a tracer on the restored material or apply a subsequent challenge. A dormant return may instead require intermediate service or a wake event. Use separate endpoint sets for these questions. No controller observes the analyst's success marks unless a physical readout is supplied and paid for.

Use the three events in Definition~\ref{I:def:event}. Write $\fserv_t$ for paid service of the declared individual on demand $t$ as in Section~\ref{d:G:sec:model}, so $F_r=\cap_{t=1}^r\fserv_t$. Restoring the instrument and funding the next opening are separate tests (Section~\ref{d:I:sub:strict}). A matched reversal here includes the renewed evidence of \eqref{d:vtag:50}. State separately any restriction on further switches, production and valid local confidence statements.

To test the constitutive role, hold inputs and the observation horizon fixed. Removing the staged candidate must still allow the incumbent to carry the load throughout the trial. Removing the seated support must make this impossible. After a successful displacement the two tests give the opposite results. A functioning organisation can lose all paths to future revision. An intact, suspended boundary may have a positive probability of restarting internally. The first missed service and the loss of the restart path can occur at different times. Neither event by itself establishes a biological criterion of death.
\subsubsection{What each operation records}
The independent inputs to the calculation are listed in Table~\ref{d:tab:measured}. In particular, we trace each stock through replacement to determine how much remains available for the next trial.

\begin{table}[htbp]
\caption{Physical observations that determine the finite experiment.}\label{d:tab:measured}
\centering
\begin{tabular}{@{}>{\raggedright\arraybackslash}p{.18\linewidth}>{\raggedright\arraybackslash}p{.345\linewidth}>{\raggedright\arraybackslash}p{.34\linewidth}@{}}
\hline
Input & Measurement & Consequence\\
\hline
Local clocks and contact geometry & Conditions, exclusion, rates or bounded supports measured on prepared patches, including failures & Formation masses, reaction words, times, cause of a missing observation\\
Control and observation ports & Record the report law under each load, the last reversible instant and permitted physical histories & Which decisions can differ across loads and the cost of obtaining evidence\\
Work and matter & Calorimetric or mechanical work increments, chemical potentials, stoichiometry, incoming packets, leaks, destruction and waste & Funding at every prefix, protection costs and bounds on new reserves\\
Resource route & Trace or intervene on the old stock and measure how much can be used after each local operation & Which reserve follows which bearer, when it is cleared, and which route can start afresh\\
Task and intervention & Set forced demands, service, deletion, switch, suspension and breach tests & Different marks on the same histories\\
Population process & Deposition probabilities, failed occupancy times, independent removal, replacement and site availability & Entry frequency, time in occupation and comparison at fixed age\\
\hline
\end{tabular}
\end{table}

We compute one-step probabilities from these observations without fitting the long-term survival rate. For instance, competing clocks of rates $k_j$ stopped at $\tau$ produce event $j$ first with probability $k_j(1-e^{-K\tau})/K$ for $K=\sum k_j>0$, and the probability of no event is $e^{-K\tau}$. For a finite generator, adding the previous event, timing phase and absorption flags to the state and exponentiating gives the law at deterministic deadlines. The convergent jump series follows by uniformising at any positive rate dominating all exit rates and conditioning on the Poisson count. Mark an early breach at first passage, even if a terminal mean would have recovered. Hidden modes need either independent preparation and interrogation or bounds over compatible kernels. If two hidden mechanisms give the same measured reports but different losses, a rate cannot be identified from those reports alone.

\noindent\textit{Conservation convention.} 
An operation may use only the stock already available. At each prefix, add the material in storage, in use, in products, in exports and in losses. In conserved elemental units this sum equals the initial stock plus imports. Routing cannot duplicate a reservoir. The corresponding first-law account in energy units includes incident work, heat, internal and chemical storage, useful output, failed tests and waste. At bath temperature $T$ one may instead charge a work reservoir in free-energy units with measured conversion losses. For each work token, specify the work needed to produce it, its efficiency and its use. Keep counts of material units separate from energy in joules. The work limit applies at each instant, even on trajectories that fail. Include reverse operation and barriers where the kinetics permit them. The work relation in Section~\ref{sec:worknew} needs a stronger microscopic calibration.

\noindent\textit{From local laws to transition probabilities.} 
Let $i$ include all persistent local modes, the recording medium, hidden conditions and bounded local working buffers. A plan uses only admissible histories, possibly a finite tree of paid observations, tests, branches and changes. Include the costs of memory, energising the system, reading, writing, disposal and holding. A fixed mechanism gives one law per physical mode, even when it cannot read that mode. Where the design allows a choice, compare feasible mechanisms or offer a menu at publicly observed sufficient states. For a given physical realisation, expand the tree of events within one period from a given state. Multiply the conditional probabilities along each path and integrate over stopping times and internal paths to obtain $p_e$ for each resolved successful event $e:i\to j$. Distinguish events whenever they differ in route, mark, guard, net use or any other recorded quantity. The remaining mass represents failure to deliver the service. Excluding a failed path from the successful transitions leaves its costs unchanged. Clocks, supplies and hidden variables may be correlated. The bounded finite alphabet in the central theorem concerns the resulting physical operations. A quantisation changes a continuous mechanism unless its cells are proved equivalent.

Write $P_{ij}=\sum_{e:i\to j}p_e$. The reference or \emph{unrestricted} operation removes only the shortage of the specified extra reservoirs. All local timing, machinery, evidence, work charges, wrong responses and risks remain. A path of length $n$ in that comparison can use at most a finite amount proportional to $n$ from those reservoirs. The comparison sets a benchmark for an individual with finite resources. Failure, skips, entry and initial capacity costs are retained in the physical calculation.

\subsubsection{From local formation to a supported population}
A substrate is specified by its local binding and removal law, neutral initial surfaces, feed, sizes and times. No mechanism is installed for free. Let $\omega$ be the complete deposition and fabrication outcome. Let $\pi_\omega$ be its probability before service, $\nu_\omega$ the subprobability row after founding, training and loading conditional on that layout, and $P_\omega$ the resolved successful kernel including stock. A local failure during preparation is charged in $c^0_\omega$ and a failed service in the one-attempt expenditure column $c_\omega$. The probability $Z(n)$ of reaching $n$ services includes the chance of entering service at all. The expected expenditure $C(n)$ includes every attempt up to that point or earlier failure. Thus
\begin{align}
 Z(n)&=\sum_\omega\pi_\omega\nu_\omega P_\omega^n\one,\label{d:eq:master}\\
 C(n)&=\sum_\omega\pi_\omega\left(c^0_\omega+
            \nu_\omega\sum_{j=0}^{n-1}P_\omega^j c_\omega\right).\label{d:eq:charge}
\end{align}
Both identities follow by conditioning at each step on the state, including any shared hidden variables. Costs can be vectors. Use ordered products for timed protocols and additional flags for events during formation. At a fixed physical time include the distribution of founding times instead of aligning all founders retrospectively. For $N$ independent preparations with probability $Z$ of the target history, the probability of observing it at least once is $1-(1-Z)^N$. As $Z\to0$, suppose that $NZ$ tends to zero, to $a\in(0,\infty)$ or to infinity. The corresponding limiting probabilities are zero, $1-e^{-a}$ and one, respectively. If a common event of probability $p>0$ disables every site, unconditional success is at most $1-p$ for every $N$. Given adequate drive, independent preparations with common conditional success probability $Z_{\rm good}$ give a conditional limit of one when $NZ_{\rm good}\to\infty$. If adequate drive is precisely the complement of the disabling event and $p<1$, the unconditional limit is then $1-p$.

A generic formation calculation uses a finite local generator $L$ on material configurations prior to occupation. Let $D$ be the set with the specified usable physical support, verified by mechanical tests. From a distribution $\nu$ outside $D$, the density of first entrance at time $t$ is $\nu e^{tL_{\bar D\bar D}} L_{\bar D D}$, obtained by evolving the process killed on entry and counting transitions into the target. This density can vanish. Some states reached on entry may preclude reconstruction. Compose the resulting row with the route and intervention calculation of Proposition~\ref{d:prop:access}. To establish closure of a maintained material role, we must show that the system itself can restore that role. A long residence time alone is insufficient. Examples below compute these probabilities from contact clocks before imposing any service condition.
\subsection{Paid control at a physical boundary}\label{d:G:sec:model}

Before comparing controllers we must specify what each can reach, what it can observe and which actions it can afford. These choices determine which histories enter the service probability.
\subsubsection{Constraints shared by all policies}

Take a bounded region or a specified finite group of regions. Designate conserved wall identities, material parent links, permitted exchange surfaces and a continuity rule. In the applications, we follow the same sealed compartment or the same pair throughout. We cannot substitute a daughter, a new enclosure or a region selected retrospectively for its success. A fused concerted displacement at a seal is allowed if the physical law has no open intermediate state.

A plant consists of the following data.
\begin{enumerate}
\item[\textup{(i)}] The initial law and environmental driving process, including any previously acquired correlations. Inherited physical records count toward the initial endowment. A claim starting from blank records must include their acquisition trials. The physical state contains geometry, loads, hidden variables, active and retained components, their wear, stores, clock, controller material and all pending operations. A passive environment may supply specified feedstock, free energy and signals. A service supplied by an outside constructor or decision maker is an assisted alternative with an explicit input channel.
\item[\textup{(ii)}] An interface with finite sets of commands and measured outputs, guards, marked transition laws and a finite number of decision opportunities up to each deadline. Between opportunities there may be continuous time, autonomous jumps, deterministic operations or physical registers with a continuous state. A kernel is the law of the whole intervening segment, including any loss before observation. Measured words, actuator positions available to the policy and writable memory have finite precision. A missing receipt is an outcome. One must include clocks, guard refusals, power changes and any other usable side channel.
\item[\textup{(iii)}] Stoichiometry and resource limits. For each store of capacity $M$, let $b$ be its initial stock and $b^\prime$ its stock at the end of the prefix under consideration. In compatible material or work units, every prefix must satisfy
\begin{equation}
 b'=b+\text{imports}+\text{converted output}-\text{consumption}
                    -\text{discard},\qquad 0\le b'\le M.                 \label{d:G:eq:book}
\end{equation}
Conversion consumes its source stock. Record carried strain, emissions, overflow and waste. No command may draw on future receipts. Time passes and the risks of leakage and loss persist during computation, waiting and clean-up. A bounded number of attempted operations, or a physical shutter, controls debits. A timed autonomous segment can also have random, almost surely finite throughput with a bounded store and an actual flow account. This last case need not have bounded integer increments and will not be used in the storage limit.
\item[\textup{(iv)}] Protected variables, minimum current or load conditions, physical collapse states, allowable suspension states, restart physics and service deadlines. These come from the physical service specification. The controller may observe only part of the challenge. The challenge may be set before sensing or may change during it.
\end{enumerate}
The state spaces on which the kernels act may be standard Borel spaces. All finite maxima below use finite commands, histories and program descriptions. We specify the finite-state restrictions needed for the qualitative graph tests. No feedback at infinitely many decision times is assumed.

Write $\cF_t$ for the history of available words, past commands, time receipts and paid local random draws at decision $t$. A physical policy is a causal transducer with an admissible initial record, instruction budget, finite storage and priced read, write, erase, actuation and coin operations. The transition kernels include autonomous material responses that the transducer does not see. To obtain an upper bound we sometimes allow a competitor to use an arbitrary history tree. It cannot change an inaccessible port, avert a physical loss or make an unaffordable operation occur. The exact optimisation restricts trees to physically implemented programs. Neither the relaxation nor the offline proof supplies data to the implemented policy.

\noindent\textit{Comparisons.} 
Compare $\Pp(\fl_1\cdots\fl_r)$ under a common initial law, cap, clock and physical plant. Also report the probability of a transfer, spending up to success or interruption, elapsed time, memory, material and exposure. If a scalar comparison is needed, subtract the expected costs at fixed nonnegative prices from the probability of success. Include the accumulated costs of all branches. Forgone use of a slot or battery is also represented by the next state and the remaining deadline. The default objective below is reliability at fixed resources. There is no claim of simultaneously minimising every debit.

\subsubsection{Service, transfer and recovery}

Let $\cC$ be the set with retained boundary and operative support, including specified protected suspension with a physically attainable restart. It can be specified by force, geometry, material and energy tests. Where restart is needed, use positive-probability return under the allowed future inputs before the retention limit, with no new individual or outside reset. Define
\begin{equation}
 \fl_t=\{\text{continuous support in }\cC\text{ and compulsory service by deadline }t\},
 \qquad F_r=\bigcap_{t=1}^r\fl_t .                                     \label{d:G:eq:event}
\end{equation}
The subscript $t$ now counts demands. Include any compulsory inter-demand operations in exactly one period. A miss ends the counted run, although the plant may still be alive and operating late. The underlying process records that distinction.

For a fixed demand, at a given state and horizon, delete a specified set of internal channels without changing the environment or inserting substitutes. Apply the deletion test of Definition~\ref{def:constitutive} to this service event. A set is disabling if its deletion leaves no feasible policy with a positive probability of continued support and required service where that probability was previously positive. Reserve \emph{cut} for a minimal such set. The test can involve several redundant channels. During a protected interval the required load is the old load. A staged part may be discarded without destroying every old-load path. A transfer changes which deletion destroys support under the new load. We trace the replacement through the local reactions that pay for it. Use the actual post-transfer service in testing this reversal. Define $\tagt_t$ to require such a handoff to a functionally different organisation on $\fl_t$. Replacing a part by a faithful copy alone is reconstruction. In some plants the compulsory actuation is functional only. In those plants no physical $\tagt_t$ is inferred from a change of control.

The later operation of the actual successor under the next input is measured by $F_{r+1}$. To study successive transformations, restrict the successful segments further by $\tagt_t$, or count actual $\tagt_t$ marks on a specified subset of challenges. All upper bounds for service also bound those joint events. Lower bounds require a separate calculation. Restoring a register or renaming a state cannot count as a further service.

\noindent\textit{Scope of the embedding.} 
The state of \eqref{d:vtag:1} includes the internal work store, damage, constructor, spare, apparatus, substrate, evidence, records of Adaptive Functional Metaplasticity (AFM) and model records. Use the actual stopped segments with \eqref{d:vtag:49}, including unsuccessful preparation, strobe, correction, return and obstruction. The controller records operations as a sequence of observations and commands, each with its cost. The catalytic system C uses the same pressurised lane throughout. Its protected window and post-transfer ablations have the meanings just given. The exchange system X has the coupled boundary of \eqref{d:vtag:37}. Only the sum of the high and low quantities is reported. The actual split at loading remains in the physical state, even if the stream changes later. Both have bounded decision schedules for the integrated finite program. A continuous trace lift can stay in the kernel. A claim about a finite learning-state matrix would require a separate reduction.

These two instances and the mechanical system in Section~\ref{d:G:sec:medium} use the same definitions. Other permitted instances include a device with a retained model of a slow drive, a passive reversible regulator, a redundant pair and an assisted repair facility. The assumptions so far do not guarantee that a staged test will be useful.

\subsection{Evidence before the irreversible choice}\label{d:G:sec:cut}

The controller must choose while there is still time to act. We first compute the best outcome available under a given restriction on observations and actions. This gives a benchmark for assessing a protected trial.

\subsubsection{Computing the best competing policy}

An observation law obtained under one measurement schedule cannot be assigned to all schedules. Fix an admissible route restriction $\cA$ by limiting the ports or actions or by severing a causal connection. For example, forbid the coupling of an expendable probe to a staged body, while retaining every other original control. A policy that can leave the probe idle pays no additional probe price. Another useful class allows the contact but permits no use of its outputs, including internal mechanical transmission. Premature loss of support is always charged.

For each successful segment, record its endpoint $j$, the vector $g$ of signed net additions to the selected stores before overflow, and $Q$, the count of physical operations of interest. Let $\theta$ weight the stock changes, $z$ weight each counted operation and $h_j$ weight the terminal state. The indicator $\one_{\fl}$ excludes service failures. For bounded variables the resulting nonnegative payoff is
\begin{equation}
  W=\one_{\fl}\exp(\theta\cdot g) z^Q h_j,\qquad
  \theta\ge0,\quad 0<z\le1,\quad h_j>0.                                \label{d:G:eq:pay}
\end{equation}
Each $\theta_k$ has the reciprocal units of stock $k$. The unweighted case requires no integrability beyond probability. These prices are for the analyst and do not supply real work. Let $K_{ao}(x,dx')$ be the joint kernel of next state and receipt $o$ given command $a$, with the physical records augmented for the chosen payoff. Use a zero continuation on irreversible misses.

\begin{prop}[The set of experiments a controller can afford]\label{loc:core-foundation-162}\label{d:rG1}\label{d:G:prop:tree}
At an observed history $H$, let $A(H)$ be the nonempty set of allowed commands, using a dummy continuation at a stopped node. For any initial measure $\nu$, finite horizon and finite port alphabets, maximise over all history trees that obey the command restrictions. The resulting upper value $U(\nu,H)$ satisfies
\begin{equation}
 U(\nu,H)=\max_{a\in A(H)}\sum_o U(\nu K_{ao},Ho a),\qquad
 U_{\rm end}(\nu,H)=\int W\,d\nu.                                    \label{d:G:eq:tree}
\end{equation}
Here $Ho a$ denotes the extended history after issuing $a$ and receiving $o$. The kernel $K$ evaluates a hidden guard without revealing its truth value to the controller. The sharp paid value for any declared nonempty finite menu of programs is obtained by maximising the corresponding fixed-tree sums over realisable programs, including their physical randomisers. The choice can depend only on what the controller has observed.
\end{prop}
\begin{proof}\label{loc:core-foundation-170}
A node carries the unnormalised joint mass of its receipt history and physical state. A chosen command partitions this mass by the next output, including failed preparation. Subtrees can be chosen separately on distinguishable branches in the unrestricted tree. Backward induction gives \eqref{d:G:eq:tree}. A randomised choice among available commands averages their values. A physical randomised operation with its own transition law is itself a command. For a finite program architecture enumerate its allowed initialisations and transition tables, enforcing identical local decisions at merged memory states. Evaluate each table with the actual operation kernels, then take the largest sum. This accounts for a memory limit that would invalidate independent subtree maximisations. Integrable additive costs can be included in the terminal record even on failures. The calculation yields a bound or guides the design. Installing a decision tree in the plant still incurs its physical costs.
\end{proof}

This is ordinary finite-horizon control \citep{adaptSmallwood,adaptRisk,adaptReach}. Here it ensures that we compare the proposed policy with all admissible alternatives. Inherited records, passive cues, waiting, reversible installation, backup operation, a different powered experiment and a model-mediated choice are all branches of the same calculation. An unrestricted policy has the value obtained without a route restriction. In a finite plant, the designated route is necessary to reach a given reliability level if and only if that level exceeds the best value without the route and is at most the unrestricted value. The next bounds avoid solving this full optimisation and expose its physical content.

\subsubsection{A bound from compulsory service}

At the start of a challenge, draw a fresh sign with equal probabilities. Compare two copies of the plant, one for each sign. When the sign is independent of all retained information and physical coordinates, the copies start from the same inherited physical state. More generally the copies may have different conditional states and observations under the two hypotheses. Couple their initial states while preserving the correct marginals. Use a common private random tape wherever the policy has the same inputs. Use the same physical noise in both copies wherever the coupling permits. Each copy must retain its correct marginal law. A response internal to the mechanics counts even if the controller does not observe it.

Fix a physical surface in the event sequence by the following requirements.
\begin{enumerate}
\item[\textup{(i)}] Every possible service must traverse a last decision or a declared bypass. At the surface, an effective setting $a$ fixes a compulsory channel. An earlier reversible attempt is part of the prefix. A branch that fails to reach the surface contributes zero. Extend such a branch by a dummy setting for comparison only.
\item[\textup{(ii)}] On a regular pair of drives the conditional chance of service in world $e$ at the surface is at most $c_e(a)$. These envelopes must hold given the coupled prefixes, with fresh terminal noise. They follow, for example, by deleting all later hazards except a necessary repair clock, or by bounding the amount of material that can still reach a load. Use a separate bound for a bypass that avoids this channel. Include any polarisation or automatic switching that affects the channel in $a$.
\item[\textup{(iii)}] A joint exceptional event of probability at most $\delta$ allows failure of the sign comparison, for example a switch of the drive. It must be possible to expose that event without selecting favourable terminal noise, or to couple to a regular reference experiment with discrepancy probability at most $\delta$. A physical bypass can instead be included as an ordinary setting with its own $c_e$.
\end{enumerate}

Write $L_e$ for arrival with support and sufficient remaining time and stock for the required operation. Set the envelope to zero if this condition fails. For a common nonempty menu of effective settings and fixed probability envelopes put
\[
 U_*=\sup_a\frac{c_+(a)+c_-(a)}2,\qquad
 V_*=\frac{\sup_a c_+(a)+\sup_a c_-(a)}2 .
\]
A passive mechanism may vary continuously even with finitely many commands. Neither supremum need be attained. More generally, use constants $0\le U_*\le V_*$ bounding the common-setting and separate-setting averages, respectively, on every regular paired prefix. A single live side contributes at most $U_*$ since both envelopes are nonnegative on the common menu. For different menus require this one-sided bound separately. Let $D$ be the event of different effective settings on two live branches. Require measurable disagreement and a measurable realised envelope on the regular event.

\begin{thm}[Limits on service and the response needed to attain it]\label{loc:core-foundation-194}\label{d:rG2}\label{d:G:th:pair}
For every such plant, every causal policy and every admissible pairing, the one-period service probability $s_\pi$ satisfies
\begin{align}
 s_\pi &\le \delta+\tfrac12\E\!\left[\sum_{e=\pm} L_e c_e(a_e)\right] ,
                                                                    \label{d:G:eq:live}\\
 s_\pi &\le \delta+U_*+(V_*-U_*)\Pp(D).                               \label{d:G:eq:resp}
\end{align}
Expectations can use regular reference prefixes, or count just the regular event. When $V_*>U_*$ and $s_\pi>U_*+\delta$, every pairing must disagree on at least $(s_\pi-U_*-\delta)/(V_*-U_*)$ of the paired experiments. A common automatic mechanism that solves both loads can make $U_*=V_*$.

Suppose further that, off a paired event of probability at most $\beta$, two live settings can differ only through the causal descendants of an interaction in a specified family $J$ before the surface. Then a policy that cannot use $J$ has $s_\pi\le U_*+(V_*-U_*)\beta+\delta$. For an unrestricted policy with $V_*>U_*$ the same lower bound on disagreement, less $\beta$ and clipped at zero, must be carried by those descendants.
\end{thm}
\begin{proof}\label{loc:core-foundation-205}
Average the two marginal service probabilities. Branches that fail to reach the cut contribute zero. On arrival the remaining compulsory service limits each term, even granting success in every other operation. Exceptional paths contribute at most $\delta$. On a common setting the pair contributes at most $U_*$. On two different settings it contributes at most $V_*$. With only one live arrival the contribution is at most $U_*$. This proves both inequalities. Separate disagreements that can arise without $J$ from those that require it. This argument requires no posterior calculation restricted to paths on which the policy chooses to test.
\end{proof}

\noindent\textit{How to establish the physical premise.} 
Unroll the primitive transition laws up to the surface as functions of their parent variables and independent random seeds, including material paths and communication delays. Fix the same seeds and the same policy for both signs. Only the analyst uses these seeds to couple the two histories. The system cannot read them in advance. Delete an edge from the potential influence graph if it cannot carry a change in its input, cannot arrive before the last latch, or requires an impossible operation by \eqref{d:G:eq:book}. For the last two tests a lower bound on travel time or a nonnegative weighted sum of conserved precursors suffices. For example, if all routes need $k$ disjoint contacts each costing at least $w$, those routes are impossible whenever the stock at the prefix plus the maximum inflow is less than $kw$. A universal later correction is ruled out only by a separate check of the downstream cut. Information that can affect only routes already missing the deadline is harmless for this comparison.

If removing all edges in $J$ disconnects the changed inputs from the effective setting, topological induction in the unrolled graph gives equality of the settings when those edges carry no difference. Include control flow, retained data, timing, passive mechanics and survival flags in this test. Known residual channels can instead be coupled to agree except on an event of probability at most $\beta$. For example, for at most $n$ adaptively invoked channels with conditional mismatch bounds $d_t$ up to the first mismatch, the union bound gives $\beta\le\sum_t d_t$. For finite output distributions a maximal coupling uses common mass $\sum_o\min(p_o,q_o)$, leaving total variation as the mismatch probability. For coupled clocks use shared events at the lower rate and an excess clock. The graph condition is sufficient. A possible causal path alone gives no positive lower bound on its efficacy.

For \emph{literal} material necessity, additionally trace the edges in $J$. They must require a body built by this individual, held outside the current indispensable cut, loaded in a manner informative about its later role, with the old channel still supporting the boundary. Their outputs must be able to affect that body's promotion, orientation or rejection. Deleting the staged body must leave an incumbent path. Without those intervention and transfer checks the conclusion concerns causal response alone. A downstream actuator driven by a separate specimen, an already aligned face, or the choice of a generic part may satisfy the response inequality without literal CR. Even with the checks, the necessity concerns the policy and the specified reliability, never every successful trajectory.

\subsubsection{The cost of distinguishing two loads}

A finite recursion on paired histories makes \eqref{d:G:eq:live} useful when sensing and delays themselves are dangerous. It also handles asymmetric, noisy, active alternatives. On each coupled prefix keep both physical states, both paid histories and actual counters. Use as terminal value half the sum of the two remaining success envelopes, with zero on missing branches. For a priced problem use an upper bound on the conditional expectation of \eqref{d:G:eq:pay} for each branch. Include terminal recharge and any interaction between sensing and survival in those envelopes. Extend an already stopped copy by a frozen state.
\begin{equation}
 B(p)=\max_{(a_+,a_-)\in I(p)}\ \min_{\gamma\in\Gamma(p,a_+,a_-)}
             \sum_{p'}\gamma(p') B(p').                             \label{d:G:eq:couple}
\end{equation}
Here $p$ denotes a paired prefix. $I$ requires equal commands at equal accessible histories, observes the route restrictions and otherwise relaxes to all commands. Physical guards are in the transition. $\Gamma$ consists of couplings of the actual next segment laws, including missing output and resources already consumed. Use the same seed for physically identical input laws where the influence argument requires this. A nonempty subfamily of couplings also gives an upper bound. Use an infimum if the subfamily need not attain a minimum.

\begin{lem}[A certificate for all sensing policies]\label{loc:core-foundation-225}\label{d:rG3}\label{d:G:lem:pair}
For finite prefixes and any nonnegative terminal payoff just described, the expected payoff of every admissible policy is bounded by the initial value of \eqref{d:G:eq:couple}. For the full coupling polytope the minimum is a finite transportation problem. The resulting upper bound need not be attained.
\end{lem}
\begin{proof}\label{loc:core-foundation-228}
Fix a physical policy, conditioning on a private randomness source independent of the drive if needed. Include physical randomiser costs and dependent results in the segment itself. For its actual commands, any legal coupling of the two next laws has the same marginal expected sum of the policy's continuation payoffs. Inductively that sum, with weights one half, is bounded by the expectation of the next certificate for every such coupling. Minimise, then relax the commands. Induction starts at the stated surface. The maximising analyst can coordinate decisions at unrelated prefixes in ways a single controller cannot, explaining possible slack. The history tree in Proposition~\ref{d:G:prop:tree} retains consistency. Continuous segment states can use any explicit measurable coupling and majorant without claiming a finite transport computation.
\end{proof}

For example, consider silent common prefixes with blind service bound $b$ and optional probes $i$. Since the two survival probabilities are equal, couple the survival indicators to agree, so both copies survive probe $i$ with probability $s_i$ and both fail otherwise. Given survival, the observations differ with probability at most $d_i$. On those branches the continuation value is at most $v_i$. If it is the last probe and unchanged histories admit at most $b_i$, the envelope is
\[
 \max\{b,\ \max_i s_i[(1-d_i)b_i+d_i v_i]\},\quad v_i\ge b_i .
\]
These hypotheses include identical live arrival probabilities and no separate evidence from timing. An independent hazard $\lambda_i$ during a fixed wait $\tau_i$ contributes $e^{-\lambda_i\tau_i}$ to $s_i$. A symmetric revealing-or-blank contact followed by optimal terminal actuation attains the formula with the corresponding exact continuation factors. Repeated probes use \eqref{d:G:eq:couple}, with time and work remaining in the state. Even a more accurate measurement can have zero value if it arrives after loss of support.

\noindent\textit{Counting interactions on surviving runs.} 
Let $Q$ count actual uses of $J$ during a period, and suppose a common upper bound $B_i(z)$ is available for $\E[\one_{\fl}z^Q\mid\text{past}]$ on each start type $i$. It can be computed by \eqref{d:G:eq:tree} or \eqref{d:G:eq:couple}. With $B(z)=\sup_i B_i(z)$,
\begin{equation}
 \Pp(F_r,\ \textstyle\sum_{t\le r} Q_t\le k)\le
 \inf_{0<z\le1} z^{-k}B(z)^r .                                      \label{d:G:eq:count}
\end{equation}
Multiply the conditional bounds in chronological order and use $z^{\sum Q_t}\ge z^k$ on the event. In particular, with a single initial stock of $k$ probes and no production, this bounds the probability of uninterrupted service for the specified number of periods. When possible, compute the joint price with the actual successor instead of multiplying independent estimates. If the policy probes only after an ambiguous cue, it may be invalid to replace $\Pp(\fl\mid Q=0)$ by the value of a policy forbidden to probe.

\subsection{When a protected trial improves service}\label{d:G:sec:build}
The preceding bound limits the probability of continued service when a competitor makes few uses of the specified interactions. To show a strict advantage, we also need a feasible trial on the same physical system. The following sufficient conditions specify what must be built, how long the incumbent must carry the load and how often the trial must identify the right setting. They also allow alternative routes to service.

\begin{enumerate}
\item[\textup{(A1)}] The initial stock, guaranteed inputs and conversion guards cover all prefixes of a finite schedule, including attempted construction, sensing, record operations, discards, abort, idle time, seating and final service. There are paid physical latches for the observations used. In branch $a$ the sum of operation cutoffs is at most the deadline. The incumbent covers the old load through the decision. A sealed displacement has no unsupported interval. After takeover, the deletion test identifies the successor as indispensable in place of the incumbent.
\item[\textup{(A2)}] A common preparation can move a functional blank to the seating port. Common operation clocks may be sampled in advance for analysis, even for steps physically executed later, provided these draws convey no information and do not fund their own prerequisites. The probability of completing this preparation with support is at least $G$ in each drive. Among completed preparations the probability of a funded protected exposure opportunity is $u$, independent of the drive. The absence of the opportunity can still permit direct seating. A resource shortage is handled by the corresponding direct branch. If even direct service is impossible, set its bound to zero.
\item[\textup{(A3)}] Given the opportunity and the required stock, a paid trial reaches a valid live actuation with probability at least $s$ per drive, including measurement, movement and storage losses beyond the common preparation. On this event the late load and the recorded orientation agree with conditional probability at least $p$ per drive. This is a joint transfer condition to be derived from the exposure and deployment physics. Correct and incorrect seating have conditional service probabilities at least $h,l$ respectively, $1\ge h>l\ge0$. Both bounds account for all subsequent losses. On the direct branch a fixed setting or a priced fair randomiser has average service at least $b_0$ conditional on the matched preparation law. One can instead use separate uniform bounds in each drive.
\end{enumerate}

If the preparation probability varies with the sign, factor out the minimum $G$ and average the two conditional guarantees for direct service with the original fair weights. This argument does not require the posterior to remain fair after survival.

If $u$ instead counts invitations, let $a$ be the common probability that the trial is affordable given invitation and preparation, with no information about the drive conveyed by that branch. Write $b_0,b_1$ for the direct guarantees on no invitation and on an unaffordable invitation, using the same averaging convention. Conditioning on these disjoint outcomes gives the attainable floor
\[
 G\{(1-u)b_0+u[(1-a)b_1+a s(ph+(1-p)l)]\}.
\]
Only the fraction $ua$ then enters the lower bound on tested changes. With informative funding, keep the separate conditional branch masses for each drive throughout.

\begin{thm}[When a protected trial can beat the comparison bound]\label{loc:core-foundation-264}\label{d:rG4}\label{d:G:th:build}
In every plant satisfying (A1)--(A3) with one available trial, a paid policy can achieve
\begin{equation}
 \Pp(\fl)\ \ge\ S=G\{(1-u)b_0+u s[ph+(1-p)l]\}.                       \label{d:G:eq:suf}
\end{equation}
For an opportunity-dependent control one may also keep the direct option if its paid value is certified larger. If matched competitors avoiding the indicated causal route have bound $U$ from Section~\ref{d:G:sec:cut}, then $S>U$ gives strict separation.

Suppose that seating the opposite orientation changes the constitutive mechanism. Fix either old orientation and let $e$ denote the fair independent sign on which (A2)--(A3) condition. Write $L$ for a supported preparation followed by the opportunity and a valid live actuation, $A$ for a record matching the late load, and $O$ for that load requiring the opposite orientation. Use the service lower bounds within each drive on the respective live match and mismatch events. With $\ell_e=\Pp(L\mid e)$ and $q_e=\Pp(O\mid L,e)$, the mass $M$ of correct successful changes on the tested branch satisfies
\[
 M=\tfrac12\sum_{e=\pm}\ell_e\,\Pp(A\cap O\cap\fl\mid L,e)
 \ \ge\ \tfrac{Gus}{2}\sum_{e=\pm}[ph+q_e-1]_+ .
\]
If the service bounds hold only after pooling the drives, define $a_e=\Pp(A\cap\fl\mid L,e)$ and use $a_e$ in place of $ph$ inside the brackets. Even with only pooled conditional accuracy and service guarantees one has $M\ge[ph\,\Pp(L)-\Pp(L\cap O^c)]_+$. A term with $\ell_e=0$ counts as zero. Under the within-drive bounds, $M\ge Gusph/2$ when the opposite sign forces an opposite late load on its live trials. If only a bound $\xi$ on the probability of losing that opposite load on those trials is known, the same branch gives $Gus[ph-\xi]_+/2$. In each case, multiplying by a lower bound on the conditional probability of physical regeneration given a counted success bounds the joint mass of success and regeneration from below.
\end{thm}
\begin{proof}\label{loc:core-foundation-278}
Use the incumbent to make the replacement and hold its detachable contact. If there is no opportunity to test, seat the replacement directly. Otherwise debit the probe and read its response before releasing the latch. A valid response selects the matching configuration. On a refusal or a timeout, quench the probe and retain the incumbent if possible, paying the cost of aborting the trial. Require a new stroke from the newly installed part. Count every abort on this branch as zero for the lower bound even if old service is possible. Multiply the conditional factors on the valid routes. Since $h>l$, the minimum over accuracies at least $p$ occurs at $p$. Averaging gives \eqref{d:G:eq:suf}. The strict comparison uses the same initial stock and prior.

For changes, within each drive (A2)--(A3) give $\ell_e\ge Gus$ and, on each nonempty live branch, $\Pp(A\cap\fl\mid L,e)\ge ph$. Intersecting with $O$ costs at most $1-q_e$. Average the two lower bounds with the original fair weights. If $q_e=1$ on the opposite draw this gives the full product from that draw alone. When only pooled bounds apply, intersect $A\cap\fl\cap L$ directly with $O$ and subtract the mass on $L\cap O^c$. A conditional regeneration bound multiplies the mass on which it is guaranteed.

Fairness of the initial draw alone cannot justify the factor of one half when the load can change. Let the old orientation be $+$ and redraw the late load independently and fairly. All preparations and live trials succeed. There is a single report channel. It gives $+$ for a late $+$ and $-$ with probability $.8$ for a late $-$. Seat accordingly, with service exactly on a match. This finite, prepaid trial has $G=u=s=h=1$, $l=0$ and $p=.9$ on either initial draw. Service reaches $.9$, but correct opposite service has mass $.4$, below $.45$. The conditional sign choice that maximises service is unique on each report, since a positive report has posterior mass $5/6$ on $+$ and a negative report identifies $-$. Thus randomisation cannot meet both targets.
\end{proof}

\noindent\textit{Deriving the factors.} 
A paid local step with a productive clock $a$, competing loss $b$ and finite shutter $\tau$ has completion probability
\[
 f(a,b,\tau)=\int_0^\tau a e^{-(a+b)t}\dd t
             =\frac{a}{a+b}\big(1-e^{-(a+b)\tau}\big).
\]
Use zero when $a+b=0$. A sequence of guarded steps with conditional lower bounds gives their product. A common holding hazard over a fixed padded interval multiplies it by its survival probability if independent. For a test with two competing rates $a_+,a_-$, a positive exposure and $a_->0$, the first mark before timeout has odds $a_+/a_-$ although the probability of a timeout still enters the overall calculation. If the mark is wrong with probability at most $\epsilon$ and a later change of the relevant load occurs with probability at most $\xi$, both conditional on the required live paths, then one may take $p=(1-\epsilon-\xi)_+$. When only unconditional error bounds are known, subtract their sum from the live mass instead. A shared physical response, or a separate bound on the change in the generator as in \eqref{d:vtag:7e}, is essential. An arbitrarily good probe of an earlier independent load predicts nothing.

These calculations require no installed probability table. A polarised mechanical response can select the setting directly. If a separate paid sensor or predictor supplies the same factors with other prices, \eqref{d:G:eq:suf} remains valid. A redundant mechanism can invalidate the common-choice ceiling itself. To improve on blind accuracy for a fresh fair sign, a predictor needs informative inputs. A predictor with lower accuracy can still deliver more service if it avoids a costly or hazardous test. Compare the full service probabilities in \eqref{d:G:eq:suf}. In C the paid predictor of \eqref{d:vtag:61} retains actual material evidence. X has no required catalytic takeover. The model in Section~\ref{d:G:sec:medium} supplies independent local causes for all four operations in the theorem.

\subsection{Continuation and recovery at a fixed endowment}\label{d:G:sec:return}

After a successful decision the system retains some stock, a set of working parts and a history of observations. We carry those quantities into the next demand to find the probability of repeated success.

\subsubsection{The state inherited at the next demand}

At each decision boundary keep the physical endpoint $x$, including actual remaining stock, identity, program phase, sensor integrity, age and material damage. The specified kernel gives the law of the next environment. If it is unobserved, the controller sees only its paid receipts. For a fixed policy let $K(x,dy)$ be the hitting law at the next prescribed observation boundary on $\fl$, and $K^T$ its restriction to $\tagt$. One can equivalently stop at the first return after a specified service, using an extra phase to prevent a spurious return at time zero. If the boundary demands another action first, include the intervening actions, inputs and hazards. When computing the probability of service alone, retain the actual endpoints of paths on which service succeeds but subsequent clean-up fails.

\begin{prop}[Continuation tests]\label{loc:core-foundation-304}\label{d:rG5}\label{d:G:prop:repeat}
For any initial law $\nu$ and fixed paid policy on the augmented process,
\begin{equation}
 \Pp_\nu(F_r)=\nu K_1\cdots K_r\one,\qquad
 \E_\nu C_{1:r}=\sum_{t=1}^r\nu K_1\cdots K_{t-1} c_t ,               \label{d:G:eq:k}
\end{equation}
where $c_t$ is the expected actual cost of one attempted period, including its failed branches. Costs stop at the first miss or at $r$. The same equations apply to a run stopped by a missing transfer with $K^T$ and its corresponding cost convention. If $K_t(x,D_t)\ge l_t\ge0$ for $x\in D_{t-1}$, the probability of service with $X_j\in D_j$ for $0\le j\le r$ is at least $\nu(D_0)\prod_t l_t$, giving the product alone when the initial law is supported on $D_0$. Upper bounds work for all histories if imposed at each reachable history.

In a finite augmented chain, a later paid change has positive probability exactly when a path of positive-probability transitions preserves the boundary and reaches an edge on which both change and service occur. For a fixed stationary policy the probability of infinitely many consecutive successful periods is positive precisely when the initial law can reach a closed stochastic class through successful transitions. It is one precisely when no miss is reachable with positive probability. Within such a recurrent class, changes occur infinitely often almost surely if and only if a change edge has positive probability.
\end{prop}
\begin{proof}\label{loc:core-foundation-314}
Condition at successive returns on the actual augmented state. The indicator of reaching attempt $t$ multiplies the whole conditional cost, which proves the sum including the last failed attempt. Induction gives the products. In a finite graph a path of positive-probability edges has positive mass. Add an absorbing state for a missed period. From every transient vertex a bounded-length path to a closed class exists. The minimum over finitely many such path probabilities is positive, so iteration gives eventual entry almost surely. Any reachable miss has positive mass. In a finite irreducible closed class every positive edge occurs infinitely often almost surely by the same bounded-path argument. This proves all assertions. For an infinite endpoint space, the probability of indefinite service is the decreasing limit of the first formula. The finite graph assertion need not apply.
\end{proof}

\noindent\textit{Recovery between serviced demands.} 
Define an independent test of the ability to act at a fixed endpoint. For example, require positive probability of an actual changed role with service on the next fresh challenge and service probability at least $\alpha$ in the same trial, with the original operation and information rules. Where the blind ceiling is below $\alpha$, a single lucky choice cannot establish this property. Compute the two probabilities jointly for each funded program. Separate maximisations could select different trees. Under partial observation, use a specified information law or require the same program for all states of a declared uncertainty set. A statewise optimum with an unobservable controller switch is only a relaxation.

Let $A$ be the set passing this test. Under a fixed finite controller, paid repair before the next deadline has hitting probability given by the least nonnegative solution $r=1$ on $A$, $r=0$ on prohibited states and $r=Pr$ elsewhere, with $P$ the physical intervening kernel. Use countdown states for a finite window. Iteration from $\one_A$ with absorbing targets gives the probability of success by each successive time limit, proving the assertion by monotone convergence. In particular $r>0$ has the path interpretation above. If $A$ uses information laws, augment by those laws for the analyst or unfold the finite history tree. The controller does not observe membership directly. Positive access on some path permits the corresponding fixed sequence on that path only if its commands are implementable. Enumeration of the paid programs handles this restriction.

For a finite fully observed state space, let $K^a(i,S)$ be the probability that an available period plan $a$ starting in $i$ succeeds and ends in $S$. To find states from which service can continue with certainty, start with the allowed region $S_0$ and iterate
\[
 S_{n+1}=\{i\in S_n:\ \exists a,\quad K^a(i,S_n)=1\}.
\]
This iteration stabilises because the state space is finite and the sets decrease. A selector on the resulting set gives sure continued service if physically implementable. Conversely a policy guaranteeing it cannot leave any iterate on a positive branch, by finite induction. For partially observed finite hardware apply the fixed-policy graph test on the product for each permitted program. This prevents a policy from selecting an action on the basis of an unobserved state.

A sealed but cold system may be unable to act yet have $r>0$ if thawing has positive probability. A missing irreplaceable transducer can give $r=0$ with the current seal intact. A vented boundary is different from both. If the probability of missing compulsory service is at least $\epsilon>0$ on every surviving history, then $\Pp(F_r)\le(1-\epsilon)^r$ regardless of recoverability. The return laws in \eqref{d:vtag:8}--\eqref{d:vtag:9} and \eqref{d:vtag:50} distinguish continued operation from returns that also carry the required tag.

\subsection{Information, protected transformation and alternatives}\label{d:sec:choice}
The return law tells us what remains after a trial. To decide whether the trial was worth its cost, compare the actions still available at the last instant when the load can be met. This section allows other organisations, including those without a learned predictor.

\subsubsection{Which responses can reach a commitment?}
Trace all paths from the hidden load to the last reversible surface, including passive mechanics, contact timing, stored predictors and external assistance. Remove a path only if causation, elapsed time or a conserved-prefix cut excludes it. For example, with initial stock $b$ and prefix inflow bound $I(t)$ a path requiring more than $b+I(t)$ before $t$ is unavailable. Use joint cuts for shared bottlenecks. Include any later corrector that can reverse or rescue the decision in the response payoffs. The controller observes only the reports and its own permitted history. It has no access to the paired counterfactual or the true label.

\begin{prop}[The value of information before commitment]\label{loc:core-foundation-337}\label{d:rS8}\label{d:prop:ceiling}
Let $z$ index demands with prior probabilities $r_z$. For a fixed admissible observation plan write $m_z(y)$ for the subprobability of reaching report $y$ in time with support, and $w_z(y,a)$ for the conditional success-weighted terminal value of feasible response $a$, including the successor. With finite reports and a common feasible menu at each report, the best expected value is
\begin{equation}\label{d:eq:ceiling}
    \sum_y\max_a\sum_z r_z m_z(y) w_z(y,a)
\end{equation}
if a paid selector can implement those actions. Otherwise this is an upper bound. Add unreported service branches with their actual values. Maximise over observation plans only in the permitted class. Consider two equally likely demands that require incompatible decisions. A correct decision pays $H$ and an incorrect one pays $L$, with $H>L$. Let $m_+$ and $m_-$ be the normalised report laws for the two demands and let $\|\cdot\|_{\rm TV}$ denote total variation distance. These laws describe an experiment reaching a report with certainty, or the conditional experiment after preparation with a common survival probability. For a response rule let $f(y)$ be its probability of choosing the positive demand at $y$. Over a nonempty family of admissible rules define $d_{\rm adm}=\sup_f\sum_y f(y)(m_+(y)-m_-(y))$. The exact supremum is $L+(H-L)(1+d_{\rm adm})/2$. When all best responses can be implemented together, this is
\begin{equation}\label{d:eq:tvnew}
  L+(H-L)(1+\|m_+-m_-\|_{\rm TV})/2 .
\end{equation}
For a restricted selector this is an upper bound. If every alternative without a particular protected interaction has total variation at most $\Delta$, substituting $\Delta$ gives a common upper bound. With a paid trial that survives the preparation with common probability $s$, fails otherwise, and then achieves discrimination $d$ with its actual response rule, the trial exceeds that ceiling exactly when
\[
 s>\frac{L+(H-L)(1+\Delta)/2}{L+(H-L)(1+d)/2}.
\]
The ratio test assumes the same conditional responses, positive denominator and $L\ge0$. Use \eqref{d:eq:ceiling} instead if preparation changes the successor, costs, selection or terminal values.
\end{prop}
\begin{proof}\label{loc:core-foundation-352}
Condition before commitment on each report. A randomised choice is a convex combination of the indicated terms. Maximisers give equality when implementable. For the fair pair, twice the probability of being correct is $\sum_y[m_+(y)f(y)+m_-(y)(1-f(y))]=1+\sum_y f(y)(m_+(y)-m_-(y))$. Taking the supremum proves the restricted formula. Choosing one on positive differences and zero on negative ones gives the total variation formula. For an attained optimum, equality requires those choices at every strict difference since every departure has a nonnegative cost with a strictly positive coefficient. For example, two perfectly revealing reports have variation one, but a selector forced to respond identically to both achieves only $(H+L)/2$. Equating the two paid values gives the crossover threshold. For a common causal coupling of the report paths, TV is at most the probability of a disagreement by the decision instant, since the probability difference of any report set is so bounded. Thus an intervention suppressing a potential signal with probability $1-\eta$ independently of load and leaving identical alternate paths gives $\Delta\le\eta$, even if the remaining response is mechanical. If existing signals already separate the loads, one must bound their \emph{joint} reports. With continuous observations use densities against the sum of the report measures and measurable finite choices.
\end{proof}

A component needed for protected experimentation need not be needed for present service. A lower bound above the causal ceiling requires an additional route that can operate before commitment. It forces a trial on a material successor only if all competing routes are covered by the exclusion. An equivalently informative predictor, reversible switch or self-aligning structure can pay less. This restriction is part of the necessity claim.

\noindent\textit{Adaptive observation plans.} 
For adaptive plans use the paired prefixes of Lemma~\ref{d:G:lem:pair}
in \eqref{d:G:eq:couple}. The comparison includes failed and skipped
tests, remaining stocks and any later opportunity to recover.
Histories that reach the same controller state must share a decision rule,
as in the proof of Proposition~\ref{d:G:prop:tree}. Let $J$ be the protected
interactions. If all other routes together allow different live
settings on mass at most $\beta$, Theorem~\ref{d:G:th:pair}
bounds every policy avoiding $J$. For $V_*>U_*$, attaining
$s_\pi$ requires transmission through $J$ on at least
$[(s_\pi-U_*-\delta)/(V_*-U_*)-\beta]_+$ of the pairs.
This gives a direct test of the funded schedule.

\begin{prop}[A sufficient physical schedule]\label{loc:core-foundation-377}\label{d:rS9}\label{d:prop:fundedschedule}
Under (A1)--(A3) and the preceding route bound, the schedule
strictly outperforms every policy avoiding $J$ if
\begin{equation}\label{d:eq:paired}
 G\{(1-u)b_0+us[ph+(1-p)l]\}>\delta+U_*+(V_*-U_*)\beta .
\end{equation}
If the opposite conditioning sign forces an opposite late load
on its live trials and matching it changes the indispensable
mechanism, the tested branch achieves such a successful change
with mass at least $Gusph/2$. Apply a regeneration factor only
when it holds conditional on the counted successes.
\end{prop}
\begin{proof}\label{loc:core-foundation-384}
Compare \eqref{d:G:eq:suf} with the no-$J$ bound of
Theorem~\ref{d:G:th:pair}. The change bound is the forced-load
case of Theorem~\ref{d:G:th:build}. To evaluate the factors, a
race of rates $a,b$ over $\tau$ contributes
$\int_0^\tau ae^{-(a+b)t}\,dt$. Sign and deployment errors
bounded by $\epsilon,\xi$ conditional on live actuation allow
$p=(1-\epsilon-\xi)_+$. With unconditional errors, subtract
their masses before conditioning. Measuring an independent
earlier sign gives no information about the late load.
\end{proof}

\noindent\textit{An onset threshold from primitive rates.} 
For a fair reversible setting with conditional outputs $H>L\ge0$, let a protected candidate expose the true contact at rate $k$ against a common deadline $\tau$, with a fair choice if no report arrives. Suppose the old support has hazard $d_0$ during exposure and compulsory work $w_0+w_1\tau$ is paid before the change. The trial value is
\[
 V(\tau)=e^{-d_0\tau}\{H-(H-L)e^{-k\tau}/2\}.
\]
This follows from the no-contact probability and the survival clock, independent in this example. For a blind alternative of value $(H+L)/2$, some positive exposure helps exactly if $k(H-L)>d_0(H+L)$ and some small positive exposure is affordable. For $d_0,k>0$, the unconstrained optimum is
$k^{-1}\log((k+d_0)(H-L)/(2d_0H))$ when this expression is positive. The time and work limits cap the feasible exposure. The sign of the derivative gives this optimum. If $d_0=0$ use the longest affordable time for an informative test. A later replenishment cannot finance the exposure. Adding a post-commitment charge or loss modifies the value of the two outcomes. Include it in the next state in \eqref{d:G:eq:tree}.

\section{The physical system and its resource balances}\label{d:block:4}
A compartment can lose its testing apparatus in the very
reaction that replaces its working catalyst. Two compartments can change how they share maintenance costs and thereby deplete the reserves for their next diagnosis.
When can the same system diagnose the problem, make the change and regain the ability to act? We prove
Theorem~\ref{d:V:thm:integrated} in
Section~\ref{d:V:sec:conjunction} after constructing the two
systems. Section~\ref{d:sec:assembly} treats the separate
problem of assembling a controller.

\paragraph{What the controller protects.}\label{learn:roles}
The continuity test applies whether or not a system learns. In a learning system, Adaptive Functional Metaplasticity (AFM) protects registered behaviour during a parameter update without requiring task identities \citep{adaptAFM}. A protected output may have no bearing on whether the apparatus survives.
In our formulation of Viability-Coupled Metaplasticity (VCM), measured physical margins help decide which changes
are urgent, which responses merit protection and when
to reopen them. Sections~\ref{d:block:7} and~\ref{d:block:8}
define the rule. Section~\ref{d:block:9} accounts for
the cost of acquiring the evidence it uses.
AFM protects a registered map, whereas a survival forecast evaluates a specific intervention from a given state at its actual cost. To assess both across repeated challenges, we must also calculate the probability of return.

\subsection{A conditional construction for a single individual}
\begin{thm}[Formation, recovery and renewed operation]\label{loc:learning-main-32}\label{d:rV1}
\label{d:V:thm:integrated}
Fix $0<\eta<1$, $0<\epsilon<10^{-4}$ and a finite
positive number of required returns. Use the observation
and actuation interface of Section~\ref{d:V:sec:joint-interfaces},
with a fresh fair challenge at each ready boundary,
and an independent
unannounced within-period clock of sufficiently small
positive rate. Within the prescribed families, there exist finite common controller resources and a nonempty relatively open set of physical rates, exposures and costs for fixed discrete capacities and wiring, with the following properties.

\emph{Catalytic compartment.} A single nonanticipating process learns a predictor and stages a replacement in the same compartment. On a successful reversal it pays for one protected update, transfers the indispensable function to the successor and renews the successor's capacity to act. The probability of
reaching its covered ready class from a formed
working compartment can be made greater than
$.995$. From any covered ready row, the joint probability of survival and a matched, funded return exceeds $.79$
on an actual reversal, measured before diagnosis.
The same bound holds when the challenge remains unchanged. Both under the fair prior and conditional on a reversal, this probability exceeds
the upper bound for any controller with the same
observations and resources and a locked actuator. The ordered return kernels obey \eqref{d:vtag:50}.

\emph{Exchange pair.} With lossy transfer and local maintenance deadlines, the same rule achieves the corresponding bound
$.91$, with renewal of the assay apparatus and
records. It uses no task identifier, mode label,
essential-port label, programmed affect or external
registry reset. In both systems, the controller acquires the frozen comparison, protects an invariant, releases the conflicting record on the basis of measured evidence and admits the successor on the basis of fresh observations.
The same controller can spend resources earlier when it anticipates a change in risk.

In both systems \eqref{d:vtag:49} and the memory balance
hold pathwise. On the event of joint coverage, at each decision
every nontrivial choice meets \eqref{d:vtag:32f} and the
applicable conditions of \eqref{d:vtag:32t}, including
the four conditional margin floors and AFM checks.
The simultaneous error probability is at most $\eta$ with
the specified allocation. For a reversal that meets the stated criteria, the reduction in fitted loss from the persistent update
exceeds $.99$ of the gain of the unrestricted same-state
comparator. We calculate the physical gains from the separate terminal probabilities. The comparison of full policies in
\eqref{d:vtag:61} charges for acquiring the predictor once.
Transducers that can reproduce each other's observations,
actions and costs on every history have the same attainable
values.

\emph{Formation.} In the independently specified
driven family \eqref{d:vtag:51}--\eqref{d:vtag:55}, with $n$ regions at
binary diversity $2^L\asymp n$, basal production
and renewable assessed transfer have distinct
onset scales $n^{-1}$ and $n^{-1/2}$ in deposition
intensity. At the second scale a full history on
one material lineage, including commissioning and
the specified number of turnovers, has probability
bounded away from zero in the ensemble when the
same initially inactive learning hardware is
supplied to every region. Without that hardware,
the material formation bound \eqref{d:vtag:57} applies to independent
regions and whenever the stated cumulative probability test holds.
Theorem~\ref{d:rV80} also gives the onset scales for dependent shapes
under independent grain fluxes.
The experiment assumes the finite learning circuit
and its control code.
\end{thm}

Recovery, formation and the predictor comparison use
Sections~\ref{d:V:sec:recovery}, \ref{d:V:sec:elementary}
and~\ref{d:V:sec:virtual-joined}, respectively. The probability bounds concern a finite number of returns. The underlying laws allow missed diagnoses, death and repeated unannounced changes. These bounds need not remain positive as the
number of required returns tends to infinity.
\subsection{The state and the physical cost of learning}

To calculate the probability of a return, we need a state that records both the physical condition of the compartment and what the controller has learned. A test can improve the controller's predictions while depleting the compartment's resources.

\begin{definition}[Physical boundary and state]\label{loc:learning-main-117}\label{d:def:physical}
Consider a single non-dividing compartment with passive external feedstock
and energy packets. Its internal state is
\[
X=(e,w,d,c,p,a,\chi,N^+,N^-,\theta,\mathsf A,\mathsf M,\mathsf T).
\]
The environment is in one of finitely many regimes $e$. The variable $w\in\{0,\ldots,W\}$ counts packets of work and $d\in\{0,\ldots,D\}^m$ records damage in $m$ components. The active constitutive mechanism $c$ and the single staged candidate $p$ each take values in $\{1,\ldots,C\}\cup\{\varnothing\}$, where $\varnothing$ means that the position is empty. The indicator $a\in\{0,1\}$ records whether the apparatus can build and test a candidate. The indicator $\chi\in\{0,1\}$ records whether the protected pocket contains a single-use assay substrate. The bounded counts $N_i^+$ and $N_i^-$ record productive and unproductive probes of candidate $i$ in the current trial. 

The plastic
parameter $\theta$ and AFM state $\mathsf A$ contain the base,
shield, projector, sketch, traces, and evidence records.
The model state $\mathsf M$ contains predictor counts, context
signatures, calibration age, and charged scratch
slots within a declared finite memory capacity.
The memory occupancy, also denoted by $m$ in \eqref{d:vtag:2b}, is a function of
$(\mathsf A,\mathsf M)$ and the finite controller
transaction phase. That phase is included in the
full hybrid state between decision epochs.
Every admitted work debit is an integer number
of these store packets. For a finite rational
debit catalogue, choose a finer common packet unit
and specify the fuel-input law and capacity in
that unit before fixing the generator.

The optional physical register
$\mathsf T$ is either empty or one bounded nonessential
protected test unit with its own finite work,
constructor, and damage coordinates. Its construction,
fuel, exposure, sensing, and disposal channels are
specified in Lemma~\ref{d:rV34}. When unused
it remains empty and contributes no transition.
The absorbing state $\dagger$
records physical failure. No external agent builds a candidate,
chooses promotion, restores an apparatus, or resets the compartment.
\end{definition}

At fixed capacities the local integer coordinates have
a finite code. For instance, successively multiply a
partial code by one more than the next coordinate's maximum
and add that coordinate. The quotient and remainder recover
each previous code and the added value. A residual clock
duration or a continuous parameter still belongs to the full
state. To use a finite transition matrix, we must justify a finite representation of every retained variable.

The regime $e$ is not given to the controller. It receives only cues drawn according to the specified law $O(\cdot\mid e,X)$ and the physical reaction
marks it can sense. The present analysis allows a fixed regime
during one challenge and an independently specified Markov
transition law between challenges. Its transition law need not be
known to the controller. The hidden-mode extension below
also permits finite-rate regime jumps during a challenge.
The fixed-regime instances set those rates to zero.

Between decision times, $\theta,\mathsf A,\mathsf M$ are held fixed
and a chosen action $u$ enables a finite-state continuous-time
reaction generator $Q_{\theta,\xi,u}$, where
$\xi=(\mathsf A,\mathsf M)$. Conditional on these internal states, the generator acts on the finite physical coordinates.
For every type $i$ and regime $e$, the channels below have nonnegative rates specified by the physical model. The first line shows which coordinates change. The second gives the rate conditional on the current state and command. Unlisted coordinates stay fixed. In the first group $\rho_e$ governs fuel input, $\lambda_{k,e}$ and $\mu_{k,e}$ govern damage and repair of component $k$, $\beta_c$ governs copying and $\sigma_i$ governs loading. A repair costs $r_{k,c}$, a copy costs $b_c$ and a load costs $r_s$ work packets.

\[
\begin{aligned}
\text{fuel input}&\quad (w,d,c,p,a,\chi)\to(w+1,d,c,p,a,\chi)\\
&\quad \text{rate } \rho_e(c,\theta),\\
\text{damage}&\quad d_k\to d_k+1\\
&\quad \text{rate } \lambda_{k,e}(c,\theta),\\
\text{repair}&\quad (w,d_k)\to(w-r_{k,c},d_k-1)\\
&\quad \text{rate } \mu_{k,e}(c,\theta),\\
\text{copy variant }i&\quad (w,p=\varnothing)\to(w-b_c,p=i)\\
&\quad \text{rate } \beta_c q_{ci}\mathbf1_{\{u=\mathrm{build},a=1\}},\\
\text{assay load}&\quad (w,\chi=0,p=i)\to(w-r_s,\chi=1,p=i)\\
&\quad \text{rate } \sigma_i\mathbf1_{\{u=\mathrm{load},a=1\}},
\end{aligned}
\]
When both probe channels are enabled, $k^s_{i,e}$ is their combined rate and $p^s_{i,e}$ is the probability of a productive result given a probe reaction. Either result costs $s_i$. A quench at rate $\sigma_q$ costs $r_q$. Spontaneous candidate loss occurs at rate $\delta_i$, whereas deliberate removal occurs at rate $\delta_i^{\rm act}$ and costs $r_{\rm discard}$.

\[
\begin{aligned}
\text{probe }+&\quad (w,\chi=1,N_i^+)\to(w-s_i,\chi=0,N_i^++1)\\
&\quad \text{rate } k^s_{i,e}p^s_{i,e}\mathbf1_{\{u=\mathrm{test},p=i,a=1\}},\\
\text{probe }-&\quad (w,\chi=1,N_i^-)\to(w-s_i,\chi=0,N_i^-+1)\\
&\quad \text{rate } k^s_{i,e}(1-p^s_{i,e})\mathbf1_{\{u=\mathrm{test},p=i,a=1\}},\\
\text{assay quench}&\quad (w,\chi=1)\to(w-r_q,\chi=0)\\
&\quad \text{rate } \sigma_q\mathbf1_{\{u=\mathrm{quench}\}},\\
\text{candidate loss}&\quad (p=i,\chi)\to(\varnothing,0)\\
&\quad \text{rate } \delta_i,\\
\text{candidate discard}&\quad (w,p=i,\chi)\to(w-r_{\rm discard},\varnothing,0)\\
&\quad \text{rate } \delta_i^{\rm act}\mathbf1_{\{u=\mathrm{discard}\}},
\end{aligned}
\]
Installing the candidate costs $h_i$ and proceeds at rate $\zeta_i$. Rebuilding the apparatus at rate $\gamma_{c,e}$ costs $r_a$ in addition to the erasure cost $r_{\rm erase}$. Closing an intact trial at rate $\gamma_{\rm close}$ incurs only the erasure cost. The rates $\delta_a$ and $\delta_c$ describe loss of the apparatus and of the constructor.

\begin{equation}\label{d:vtag:1}
\begin{aligned}
\text{promotion}&\quad (w,c,p=i,a,\chi)\to(w-h_i,i,\varnothing,0,0)\\
&\quad \text{rate } \zeta_i\mathbf1_{\{u=\mathrm{promote},a=1\}},\\
\text{apparatus renewal}&\quad (w,a=0,\chi,N^\pm)
 \to(w-r_a-r_{\rm erase},a=1,\chi=0,N^\pm=0)\\
&\quad \text{rate } \gamma_{c,e}(\theta)\mathbf1_{\{u=\mathrm{rebuild}\}},\\
\text{trial close}&\quad (w,a=1,\chi,N^\pm)
 \to(w-r_{\rm erase},a=1,\chi=0,N^\pm=0)\\
&\quad \text{rate } \gamma_{\rm close}\mathbf1_{\{u=\mathrm{close}\}},\\
\text{apparatus decay}&\quad a=1\to0\\
&\quad \text{rate } \delta_a,\\
\text{constructor loss}&\quad c\to\varnothing\\
&\quad \text{rate } \delta_c(e,\theta).
\end{aligned}
\end{equation}

A channel is disabled when its work debit exceeds $w$ or its destination leaves the declared finite state space. A
candidate copy distribution $q_{ci}$ is fixed by the copying
chemistry, with $\sum_i q_{ci}=1$ for each active $c$, and is independent of the hidden future regime. A saturated probe counter disables its own channel. The binary mark law above requires both destinations to be available.
The costs of erasure, active discard, loading and quenching,
$r_{\rm erase},r_{\rm discard},r_s,r_q$, respectively, are strictly positive.
Loading takes time and work. The first productive or
waste probe consumes the substrate, disabling both probes
until the next load. If the substrate remains at the deadline, the control phase prevents further probing.
The pocket must be quenched at its stated cost and latency,
or cleared by a permitted terminating operation, before
reuse. Each load imports one substrate packet. The system exports that packet exactly once, when $\chi$ changes from one to zero. This includes clearing a loaded pocket on apparatus
renewal after decay. The full attempt includes the loading time and the hazard to the incumbent during loading. The conditional
race starts with the substrate already loaded.
Physical failure occurs at $d_k=D$ for any indispensable damage
coordinate or on loss of the sole active constructor. This stopping time is specific to the model. It does not define death for biological organisms in general.
For a declared constitutive challenge, the augmented physical
phase may also require an indispensable catalytic reaction
or repair of a registered indispensable damage stock by
a specified deadline. If the required event has not occurred,
the external challenge imposes the registered lethal damage
transition at that deadline. Here the challenge itself causes failure. Loss of the capacity for future adaptation alone need not cause death. The full hybrid state includes the elapsed time and the work spent.

At each decision time, the internal controller may wait, build, load, test, quench, discard, promote, rebuild, close or initiate an AFM--VCM learning transaction. The action is measurable with respect to the
controller's cue, reaction-mark, memory, and work-store history.
Starting a timed test opens an internal monitor and debits
$r_{\rm timer}>0$ work at that decision epoch. Its physical
clock runs concurrently with the stated assay interval.
The monitor distinguishes a productive event from its absence
at the registered deadline without a free outcome label.
Any other controlled actuation not already charged by a
reaction has a declared nonnegative control debit.

A learning transaction changes $\theta,\mathsf A,\mathsf M$
according to the AFM algorithm, subject to the VCM gate
defined in \eqref{d:vtag:32f}. Sensing, probe, memory, parameter-write,
shield, reopening and inference instructions debit work as they
execute. Physical events may intervene between instructions.
For a discrete viability readout in the
finite witness, a guarded transition at
positive rate $\kappa_{\rm ro}$ first
debits $b_{\rm ro}+b_{\rm mon}>0$
work, writes the post-debit
$(w,c,d_1,d_2)$ into one finite
register of $\mathsf M$, and
atomically activates the event
monitor for the following refill
window. Here $b_{\rm ro}>0$
and $b_{\rm mon}>0$ are the
separately accounted readout and
monitor-activation costs. Physical
failure or timeout before completion
produces no usable mark.

Once activated, the monitor counts admitted fuel inputs, repairs, damage and constructor events. Each event triggers a coupled transition of a bounded latch, paid for when the monitor was activated.
The controller abstains on exceeding the event or time limit. During this window it permits no untracked debit. Starting at the post-debit reading, add one for each admitted fuel input and subtract the applicable repair cost at each repair. On reaching $W$ before failure within the limits, the controller knows the store is full. The paid readout and subsequent marks also determine the current constructor and damage registers. Silent loss of a candidate or apparatus can still prevent readiness.
It computes the VCM baseline at
that time. Subsequent computation
and action costs are included
in the compared bundle generators.

This procedure charges a finite
positive sensing and memory cost
without requiring a further readout that would itself lower $w$ again.
Before a successful promotion or closure of a trial, any test
evidence needed beyond this cycle must be written into
the bounded model or AFM memory by such a paid
transaction. The renewal and close channels then
erase per-cycle counters at the displayed work cost.
Erasure is not a hidden reset or a free source of
new memory capacity.
The old $c$ remains active during a staged test. A promotion
reaction physically replaces $c$ with $p$ and consumes the
apparatus. Post-promotion renewal must be performed by the
new active type.
In the examples of one-shot challenges below, repair and
catalytic outcome-latch bits belong to the augmented
physical phase. When the successor pays to renew the apparatus, the reaction restores these bits to their initial configuration for the next challenge.
Its declared $r_a$ debit includes this internal reset.
The latch cannot be externally cleared for free.

\begin{lem}[Exact pathwise work balance]\label{loc:learning-main-337}\label{d:rV2}
Let $N_f(t)$ count admitted fuel-input events and let $N_j(t)$
count each admitted work-consuming reaction of cost $r_j$.
Index target transactions by $k$. Let $C_{\mathrm{learn},k}(t)$
and $C_{\mathrm{ctrl},k}(t)$ be the cumulative work debited
through time $t$ by their respective learning and control
instructions, including timed monitoring. Each instruction
outside the reaction list enters exactly one sum at its execution
transition. Count the executed prefix even for a call still in
progress or subsequently aborted. The sums are zero before the
first charge. Every reaction debit, including one invoked by a
transaction, enters only $\sum_jr_jN_j(t)$. Before absorption,
\begin{equation}\label{d:vtag:2}
w(t)=w(0)+N_f(t)-\sum_j r_jN_j(t)
 -\sum_k\bigl[C_{\mathrm{learn},k}(t)+C_{\mathrm{ctrl},k}(t)\bigr].
\end{equation}
Completing an experiment with total debit $B$ from $w<B$
requires at least $B-w$ admitted fuel packets. A rule that reserves the full cost at entry must verify that the required work is available before the experiment begins.
\end{lem}
\begin{proof}\label{loc:learning-main-357}
Every generator jump in \eqref{d:vtag:1} changes $w$ by exactly its displayed
increment or debit. Each learning or control instruction outside
that jump set subtracts its declared price at the corresponding
instruction transition. Summing in execution order through $t$
cancels the intermediate stocks and gives \eqref{d:vtag:2}.
The store rejects an input when the stock has reached $W$. Therefore
$N_f$ counts only admitted events.

With one packet, the controller can start a sequence of two unit-cost instructions. Without a further input, it cannot complete the second instruction. With finite dominating jump rates there are almost
surely finitely many physical opportunities on a bounded
horizon. Positive integer instruction prices bound the
number of executed instructions by the initial stock plus
the admitted inputs. If a separate control convention allows costless operations, it must exclude instantaneous infinite
loops.

\end{proof}

\begin{lem}[Material balance in the working compartment]\label{loc:learning-main-380}\label{d:rV3}
Let $P=\mathbf1_{\{p\ne\varnothing\}}$ and
$A_c=\mathbf1_{\{c\ne\varnothing\}}$. Count only
admitted reactions before absorption. If the absorbing transition is included, use its material endpoint and count its flows on both sides. The following
coordinates refer to the target compartment. The
optional test unit has the separate balance \eqref{d:vtag:21f}.
Then, pathwise,
\begin{equation}\label{d:vtag:2a}
\begin{aligned}
P(t)&=P(0)+N_{\rm build}(t)
 -N_{\rm candloss}(t)-N_{\rm discard}(t)
 -N_{\rm promotion}(t),\\
A_c(t)&=A_c(0)-N_{\rm constructorloss}(t),\\
a(t)&=a(0)+N_{\rm renewal}(t)
 -N_{\rm promotion}(t)-N_{\rm apparatdecay}(t),\\
\chi(t)&=\chi(0)+N_{\rm load}(t)
 -N_{\chi\downarrow}(t).
\end{aligned}
\end{equation}
Here $N_{\chi\downarrow}$ counts precisely the jumps in
\eqref{d:vtag:1} that take a loaded pocket to an empty one.
A build imports one candidate-material packet.
Apparatus renewal and assay loading import their
respective material packets. Candidate loss or removal,
promotion, apparatus decay, and pocket emptying
export the displaced packets. Promotion transfers
one staged packet to the active role and exports
the old active packet, so $A_c$ does not change.
Memory writes reconfigure a fixed physical memory
capacity and export dissipated work as heat. They
do not create a new material packet or extra capacity.
\end{lem}
\begin{proof}\label{loc:learning-main-412}
Read the four token increments from every channel
in \eqref{d:vtag:1}. Count each affected indicator, including
any simultaneous emptying of the assay pocket.
Promotion removes the candidate and apparatus
tokens and replaces the active token one for one.
Induction
over the finite jump sequence proves \eqref{d:vtag:2a}, exactly
as for the work balance \eqref{d:vtag:2}. The stated external
imports and exports are the complementary
stoichiometric entries for these internal tokens.
\end{proof}

\begin{lem}[Work and memory used by each controller instruction]\label{loc:learning-main-425}\label{d:rV4}
Fix the finite rational controller implementation used
in a declared instance. Its instruction alphabet
$\mathcal O$ contains each actually invoked paid
read, arithmetic or interval operation, posterior
or trace update, sketch insertion, shield and endpoint
check, parameter write, record or evidence write,
commit, erase, and program evaluation. An instruction
represented by a reaction jump belongs to the
reaction sum in \eqref{d:vtag:2} and is excluded from
$\mathcal O$. All remaining executed target
instructions belong to exactly one target
learning or control transaction.
For each $o\in\mathcal O$, declare a strictly positive
integer packet debit $b_o$, a finite duration law, and a
memory-slot change $\Delta m_o\in\mathbb Z$.
The physical reaction clocks continue through that
duration. An instruction is enabled only if the
current stock and the resulting memory occupancy satisfy
$w\ge b_o$ and $0\le m+\Delta m_o\le M$, where $M$
is the fixed target memory capacity.
Let $N_{o,k}(t)$ count executions of $o$ through time $t$
in transaction $k$, including any before interruption.
Write $N_o(t)=\sum_k N_{o,k}(t)$. Then
\begin{equation}\label{d:vtag:2b}
C_{{\rm learn},k}(t)+C_{{\rm ctrl},k}(t)
=\sum_{o\in\mathcal O}b_oN_{o,k}(t),
\qquad
m(t)=m(0)+\sum_{o\in\mathcal O}
\Delta m_oN_o(t).
\end{equation}
The two instruction classes are disjoint. Summing the first identity
over $k$ and substituting in \eqref{d:vtag:2} gives the refined
work account
\begin{equation}\label{d:vtag:2c}
w(t)=w(0)+N_f(t)-\sum_jr_jN_j(t)
-\sum_{o\in\mathcal O}b_oN_o(t).
\end{equation}
During each finite AFM--VCM call the controller stores tentative values in paid temporary memory. It changes the protected records and active parameter only after the AFM checks and the proposed VCM test succeed. This final change has its own cost. If the controller stops early, it recovers none of the work already spent. The temporary memory remains occupied until erasure or reuse is paid for. The controller abstains if the available instructions cannot complete the certified arithmetic or the required endpoint checks.
Preallocated physical readout and apparatus
counters are charged by their reaction channels
and do not add memory slots. Test-unit
shadow instructions use the same alphabet and
guards on the local work and memory registers,
with separate counts $N_o^{\rm T}$. Their work
costs enter \eqref{d:vtag:21e}, and disposal exports
their fixed sites through the shell in \eqref{d:vtag:21f}.
\end{lem}
\begin{proof}\label{loc:learning-main-476}
Mark each admitted physical or controller
transition by exactly one reaction or instruction
type. The guards give nonnegative work and bounded
occupancy after each transition. Induction over
these transitions gives \eqref{d:vtag:2b}--\eqref{d:vtag:2c}, including
the executed prefix of an interrupted call.
The controller stores tentative values separately.
On each prefix with no commit the installed registry is
unchanged. A later interruption cannot reverse an earlier
paid commit. Temporary memory freed on a terminating path
is counted only at its actual release.
\end{proof}

\begin{lem}[When refilling can finance a sequence of instructions]\label{loc:learning-main-490}\label{d:rV5}
Consider a prescribed successful branch in the finite implementation of the instructions and reactions.
Split any composite arithmetic operation into
finitely many instructions and divide the branch
at every work-consuming reaction. Let
$b_{\max}<\infty$ bound the debit of each resulting
paid step. The number of steps may
depend on the work capacity or requested precision.
Suppose the branch remains in states with an active
constructor, a positive admitted fuel-input rate
whenever its store is below capacity,
finite competing rates, and the declared memory
capacity for its scratch and records. Assume its
required computation and reaction outcomes each
have positive probability under their physical
completion laws. If
\begin{equation}\label{d:vtag:2d}
W\ge b_{\rm ro}+b_{\rm mon}+b_{\max},
\qquad
K_{\rm mon}\ge b_{\rm ro}+b_{\rm mon}+b_{\max},
\end{equation}
where $K_{\rm mon}$ is the prepaid monitor's
fuel-event capacity for this refill protocol,
then, starting with a paid full store, each single step leaves enough work for a readout and monitor activation in the absence of other debits. The resulting deficit lies within the monitor's counting capacity. Thus the same capacity bound suffices at every step of a finite call whenever the intervening counted refills preserve the required observations, guards and timing with positive joint probability.

More generally, let $\mu$ give the actual initial state, including any paid preparation. For a fixed admissible controller let $B_j$ be the subprobability kernel for completing step $j$ with its prescribed outcome. Let $F_j$ describe the intervening paid readout and monitored refill through the first certified full store. Keep the clock, records and all pending instructions in both kernels. Kill a trajectory on failure, overflow, a missed guard or a violated branch condition. For $n$ steps the exact test for this insertion protocol is
\[
  \mu\left(\prod_{j=1}^{n-1} B_j F_j\right) B_n \one>0 ,
\]
where factors act from left to right in time and the expression for one step is $\mu B_1\one$. Include a final refill in the specification if required. The test applies at a fixed deadline or with unrestricted finite completion times. All inputs, monitoring costs, latencies, scratch occupancy and aborted alternatives enter \eqref{d:vtag:2}--\eqref{d:vtag:2c}. The same conclusions apply to a shadow call with its own local channels, guards and accounts \eqref{d:vtag:21e}--\eqref{d:vtag:21h}.
\end{lem}
\begin{proof}\label{loc:learning-main-522}
Put $r=b_{\rm ro}+b_{\rm mon}$. From $W$ a step costing $b\le b_{\max}$ leaves $W-b\ge r$. The guarded readout registers the stock after its joint debit $r$. With no intervening debits the deficit is at most $b+r\le K_{\rm mon}$. Each admitted fuel jump reduces it by one. At the last such jump the stock is again $W$, so induction uses only the largest individual debit even when the number of steps grows with $W$. Other monitored events must fit their own budgets.

Conditioning successively on the actual completion states gives the displayed probability. If the controller can be chosen, the supremum over admissible controllers is positive exactly when at least one policy succeeds with positive probability. Finite completion is the increasing union over integer deadlines, keeping every internal time guard in force. In particular, a feasible ordered route with slack can be certified by assigning intervals to its jumps and time to its deterministic operations. Positive required rates and finite competing rates on each constant-rate interval give positive probability to the prescribed order without interruption. This argument requires a feasible route through the actual post-refill states.

For example, if the required jump rate is at least $b>0$
and all exit rates combined are at most $B$ both before and
after it, the probability of exactly one such jump and no other jump in a slot of length $t$ is at least
$\int_0^t b e^{-Bs}e^{-B(t-s)}\,ds=bt e^{-Bt}$.
These bounds can be multiplied when each successive slot is feasible conditional on the prescribed outcomes in the earlier slots.

To see the obstruction, take $W=K_{\rm mon}=4$, $b_{\rm ro}=b_{\rm mon}=1$ and $b_{\max}=2$. After a unit debit, a scheduled readout can register one unit of stock if no fuel arrives first. Require that mark from the scheduled instruction. Inserting a separate readout and full refill between the two instructions leaves four units of stock just before the scheduled readout on the branch with no other debits. It now registers two. The work bound holds, but the probability of the specified branch under this insertion is zero. Even when the product is positive it gives no uniform reliability or net benefit from waiting.
\end{proof}

\begin{lem}[Protected candidate ablation]\label{loc:learning-main-539}\label{d:rV6}
Fix a state with $c\ne\varnothing$, $p=i$ and $a=1$.
Delete only the candidate by setting $p\leftarrow\varnothing$.
The incumbent's repair and fuel channels remain available.
A feasible sequence of incumbent operations using no
candidate-dependent reaction remains possible if the same
commands can be issued on the changed history. Evaluate
its probability with the actual killed generator after
deletion.
\end{lem}
\begin{proof}\label{loc:learning-main-549}
In \eqref{d:vtag:1}, the fuel, damage, and incumbent repair channels do not
require $p=i$. Loading, probing, candidate loss, discard and promotion
do require a staged candidate. Removing it disables these channels
and frees the slot for copying, which requires $p=\varnothing$.
Induct along the prescribed jumps. On the original
candidate-independent path the spare slot remains occupied, so
no copy occurs. On the deleted path each chosen channel
retains its guard and a positive rate. A newly competing
copy can change the probability of the path. A fixed
feedback rule may also issue a different command when it
observes the empty slot. In that case the support argument
requires an admissible policy reproducing the necessary
commands. Literal deletion leaves the pocket unchanged.
A disposal reaction that clears it has a further material
effect.
\end{proof}

\subsection{Which mechanism carries the load after replacement?}
\label{d:V:sec:cut}

Apply Definitions~\ref{def:constitutive} and~\ref{def:reconstruction} to these internal reactions. The permitted policies are measurable with respect to the paid history, and the boundary, environment and feedstock law remain fixed under deletion. Use $R_H(x)=R_H(x;\varnothing)$. Transfer precedes restoration of the staging and testing mechanism in the same compartment. A single path of positive probability gives no uniform reliability guarantee.

\begin{thm}[How the indispensable role changes hands]\label{loc:learning-main-572}\label{d:rV7}
Use the protected trial window during which the incumbent
can support the old requirements. Assume an enabled
incumbent repair and fuel continuation over this window
under commands also feasible after candidate deletion,
the constructor-loss transition in \eqref{d:vtag:1}, and
a staged candidate $i$ with no indispensable channel
before promotion.
Immediately before promotion, removing $i$ leaves an
incumbent continuation path while removing $c$
causes failure. The paid promotion reaction in \eqref{d:vtag:1}
consumes the operative $c$ token and installs $i$
as the active constructor. Immediately afterwards,
removing the old $c$ token has no further effect,
whereas removing $i$ causes failure. On a counted handoff, the new type has a positive probability of performing its required function and restoring readiness. This proves reversal for the stated service tests. For the readiness version of Definition~\ref{def:constitutive}, the undeleted incumbent route and its continuation after candidate deletion must also reach readiness in the old window. The rebuild restores the apparatus and clears its counters. At that jump readiness holds exactly when all remaining return conditions hold in the resulting state, including enough work for the next initiation. If a separate inlet is required, full funding also requires the next opening payment.
\end{thm}
\begin{proof}\label{loc:learning-main-588}
Before promotion the state has $(c,p=i,a=1)$. Lemma~\ref{d:rV6} preserves the specified incumbent continuation. By the constructor-loss rule, removing $c$
enters
$\dagger$. The promotion jump changes the material
role state to $(i,p=\varnothing,a=0)$ and pays
$h_i$ work. No old $c$ channel remains operative,
so ablating the displaced token cannot alter the
post-promotion generator. Deleting the new active
$i$ enters $\dagger$. On a successful route the enabled continuation after promotion supplies the positive undeleted probability in Definition~\ref{def:constitutive}. For a general state law let $S$ denote success and $q$ its conditional probability given the history at promotion. Then $\PP(S\cap\{q=0\})=\E[q\Ind{q=0}]=0$. This gives the claim almost surely on successful paths. There is no fission or external reset.

To verify the stronger test for the incumbent, for instance, retain the old service, pay for disposal of any remaining candidate, close the intact trial under \eqref{d:vtag:1} to clear the substrate and counters, and admit fuel to cover the next initiation. After deleting the candidate, omit the disposal step. If both schedules fit within the old window with time to spare, all prefix guards satisfied and positive required rates against bounded competing rates, assigning each jump a short interval gives positive probability on each route. A path that merely keeps the incumbent operating need not clear a single outstanding counter by that deadline.

Writing $w^-$ for the stock just before renewal, the new stock is $w^--r_a-r_{\rm erase}$. For immediate copying the spare slot must be free, some $\beta_i q_{ij}$ must be positive and $w^-\ge r_a+r_{\rm erase}+b_i$. These are the copy guards, in addition to the other conditions for return. For example, take four units remaining after assessment, unit costs for promotion and a required repair, $r_a=r_{\rm erase}=1$ and $b_i=1$. With no intervening inflow or other debit these steps leave three, two and finally zero units. All three reactions can occur before loss with positive probability at finite positive rates, yet a new copy is disabled. A subsequent loss before input can prevent any return.

To account for the four remaining units, start with eight units and spend one each on copying, loading, arming
the monitor and obtaining a probe mark. If future inlet and damage channels are enabled,
eight further admitted packets and a nonlethal damage
increment can instead restore the prescribed full starting
class. The latter path also needs its own time and supply.

For an exact test let $\sigma$ be the first rebuild after the first promotion of the attempt. Let $J_x(ds,dy)$ give its time and resulting full state before failure, excluding paths with a strictly earlier first return. Carry the event history needed to evaluate $E$ in Theorem~\ref{rV16} as part of the mathematical state, with no extra observation for the controller. Let $G_t(y,A)$ be the probability that the first entry into the entire ready set from $y$ occurs before failure within time $t$, lies in $A$ and satisfies $E$. A first entry outside $A$ or without $E$ contributes zero even if a later entry would qualify. At an already ready $y$ use the immediate indicator of membership in $A$ and of the required tag, including zero on an untagged return. Then
\[
 K_D(x,A)=\int_{[0,D]\times\mathsf X} J_x(ds,dy)\,G_{D-s}(y,A),
\]
where $\mathsf X$ is the full state space. Every counted transfer in this chemistry must pass through $\sigma$ because promotion consumes the apparatus. Conditioning there proves the identity by Theorem~\ref{rV16}. In \eqref{d:vtag:8} a rebuild that leaves the attempt alive but short of readiness is an internal transition of $T$. Only actual tagged first arrivals contribute to $B$.
\end{proof}

Two examples show that reconstruction and revision can occur separately.
Setting all variant-copy rates to zero while
retaining incumbent repair and apparatus restoration
allows self-reconstruction without constructive
revision. Conversely, a single funded sequence of staging, testing and
promotion with $\gamma_{i,e}=0$ in every reachable regime may transfer
the current role but cannot renew the capacity
for a further constructive revision. Renewable agency requires both capacities. The active
constructor label in \eqref{d:vtag:1} is shorthand for the
actual catalytic channel set and promotion
stoichiometry. In a general chemistry, the cut set that serves this role must be derived from the reactions.

\section{Testing a replacement while service continues}\label{d:block:5}
A trial must tell us how a candidate will perform once installed. To predict whether the system can test another candidate, we must also account for the chance of losing the apparatus before its next use.

\subsection{From trial kinetics to installed operation}

The central measurement is the probability that a candidate repairs damage once installed. A trial instead measures the chance of a productive reaction in a protected pocket. We first link these two probabilities through a shared reaction rate. We then use the generator to bound the error when trial and operating conditions differ. The resulting forecast informs the decision to install the candidate. Only the subsequent reactions determine whether the installation succeeds.

\begin{definition}[Protected catalytic race]\label{loc:learning-main-643}\label{d:def:race}
Fix an initial regime $e$ during a finite challenge. The system spends fuel to supply a staged candidate of type $i$ with an assay substrate. The productive reaction catalysed by the candidate occurs at rate $k_{i,e}$.
An assay-waste reaction occurs at rate $b_e>0$. The first reaction
terminates that assay and is physically recorded as $Z=1$ or $0$.
The incumbent remains the active constructor. Replacing the substrate and storing the record each incur a specified positive debit from $w$. After promotion, the same candidate-catalysed
microscopic reaction, on an indispensable substrate, competes with
an irreversible damaging reaction at rate $h_e>0$. The reaction
constant $k_{i,e}$ is shared because the candidate catalyst and
local substrate chemistry are unchanged. The rates $b_e$ and $h_e$ describe independently specified reaction channels.
\end{definition}

The race starts from a state with $\chi=1$ and is implemented
by the probe channels in \eqref{d:vtag:1} with
$k^s_{i,e}=k_{i,e}+b_e$ and
$p^s_{i,e}=k_{i,e}/(k_{i,e}+b_e)$.
The post-promotion reaction and damage channels are added to the
same generator, with their ordinary work and damage increments.
The common $k_{i,e}$ is a microscopic hypothesis that can be checked experimentally. It does not require the success probabilities during testing and after installation to coincide. If staging modifies the chemistry, the generator
bound below supplies an error allowance.

\begin{thm}[Exact kinetic transfer and paid inference]\label{loc:learning-main-670}\label{d:rV8}
In the protected catalytic race, condition on a probe completion of positive probability while both reaction destinations and debits are admissible. With the same stopping rule for the two as yet unseen marks,
the probability of a productive stage mark is
\begin{equation}\label{d:vtag:3}
p^s_{i,e}=\frac{k_{i,e}}{k_{i,e}+b_e}.
\end{equation}
In the continuously enabled local race of repair and damage alone, the probability that the indispensable post-promotion repair
occurs before damage and before time $t>0$ is
\begin{equation}\label{d:vtag:4}
f_{i,e}(t)
=\frac{k_{i,e}}{k_{i,e}+h_e}
 \bigl(1-e^{-(k_{i,e}+h_e)t}\bigr).
\end{equation}
Hence, when $b_e,h_e$ are fixed by the same reaction specification,
the staged probability determines the post-promotion probability
through
\begin{equation}\label{d:vtag:5}
k_{i,e}=\frac{b_ep^s_{i,e}}{1-p^s_{i,e}},
\qquad
f_{i,e}(t)=
\frac{b_ep^s_{i,e}}{b_ep^s_{i,e}+h_e(1-p^s_{i,e})}
\left[
1-\exp\left\{-t\left(
h_e+\frac{b_ep^s_{i,e}}{1-p^s_{i,e}}
\right)\right\}
\right].
\end{equation}
Suppose at most $J$ prespecified candidate--context pairs
are assayed in a fixed regime. Count each completion of this
two-clock race at the instant of the reaction, with a paid
substrate reset between assays. Let
$\widehat p_{i,n}$ be the mean of the first $n$ such marks and set
\begin{equation}\label{d:vtag:6}
r_n(\eta)=
\sqrt{\frac{\log(2J n(n+1)/\eta)}{2n}},
\quad 0<\eta<1 .
\end{equation}
With probability at least $1-\eta$, simultaneously for every
pair and every $n\ge1$ that is physically observed,
$|\widehat p_{i,n}-p^s_{i,e}|\le r_n(\eta)$.
Applying the increasing map in \eqref{d:vtag:5} to
$[\widehat p_{i,n}-r_n,\widehat p_{i,n}+r_n]\cap[0,1]$,
using its limit at $1$, gives a time-uniform confidence interval for
the selected candidate's local post-promotion race probability
when $b_e,h_e$ are known. For uncertain rates, take the union over their admissible values and account for any calibration
error as in Lemma~\ref{d:rV9}. Coverage holds even when the data determine both the candidate and the stopping time.
\end{thm}
\begin{proof}\label{loc:learning-main-720}
For independent exponential clocks of rates $k$ and $b$, the
chance that the $k$ clock rings first is $k/(k+b)$. For the
post-promotion race, the density of a productive first reaction
at time $s$ is $k e^{-(k+h)s}$. Integrating over $0\le s\le t$
gives \eqref{d:vtag:4}. Solving \eqref{d:vtag:3} for $k$ and substituting gives \eqref{d:vtag:5}.
The right side of \eqref{d:vtag:4} increases with $k$, and $k$ increases with
$p^s$, so the transfer map is increasing. For the actual first repair with further guards, let $Y(v-)$ indicate that the system is alive, the race unfinished and the repair enabled just before $v$. Its count stopped on completion or damage has intensity $kY(v-)$. Integrating and taking expectations gives the actual repair probability $\E\int_0^t kY(v-)\,dv$. For example, an additional independent killing clock of rate $d$ gives $\int_0^t k e^{-(k+h+d)v}\,dv$. The same inferred $k$ enters both calculations.

While both destinations are admissible, the two intensities
are in the fixed ratio $k:b$. Equivalently a clock of rate
$k+b$ rings and a fresh Bernoulli mark with mean $k/(k+b)$
selects the reaction. This construction reproduces each
channel intensity conditional on the entire past. A
deadline, work guard, loss or paid quench can stop the clock
before a ring. When only one destination is admissible, its separate clock can fire, but the sign of that event is forced.
The two-clock sample excludes such events. We can therefore
supply each pair's two-clock completions in order from an
independent sequence of potential Bernoulli marks, including
after retries. Loss or a later decision can truncate the
revealed prefix. The probability bound is unconditional
over these histories. For each potential sequence and fixed $n$,
Hoeffding's inequality
gives
$\Prob(|\widehat p_{i,n}-p^s_{i,e}|>r_n)
 \le 2e^{-2nr_n^2}
 =\eta/[J n(n+1)]$ \citep{adaptHoeffding}.
Summing over $n\ge1$ and the $J$ pairs bounds the probability of any coverage error by $\eta$,
since $\sum_{n\ge1}[n(n+1)]^{-1}=1$. Outside this error event, the intervals cover the true probabilities at every observed prefix of completions, even under adaptive selection. Work and survival constrain how many observations the experiment yields. We account for censored exposure separately in \eqref{d:vtag:6a}.
\end{proof}

The conversion above uses a known competing rate. If the controller must estimate rates as well, the time spent waiting for a reaction carries information even when the test ends before the reaction occurs.

\begin{lem}[Calibrating rates from observations]\label{loc:learning-main-758}\label{d:rV9}
For pair $i$ in a fixed regime $e$, write $k=k_{i,e}$,
$b=b_e$ and $\lambda_{i,e}=k+b$. The two probe reactions
can lose access to their counters at different times.
For $\sigma\in\{+,-\}$ let $Y_{i,\sigma}(t-)$ be the
predictable indicator that immediately before $t$ the
compartment is alive, $u=\mathrm{test}$, $a=1$, $p=i$,
$\chi=1$, the system can afford the debit and the entire destination of reaction $\sigma$ is admissible, including $N_i^\sigma+1$.
Let $M_{i,\sigma}$ count its completions in this epoch and
$A_{i,\sigma}(t)=\int_0^t Y_{i,\sigma}(v-)\,dv$. The
compensators of the two counts and of their sum are
\[
 kA_{i,+},\qquad bA_{i,-},\qquad kA_{i,+}+bA_{i,-},
\]
respectively. These cumulative counts are distinct from
the local counters erased on trial closure.

To measure $\lambda_{i,e}$ directly, use the same
two-clock restriction on time and on completions. Set
\[
 Y_i=Y_{i,+}Y_{i,-},\qquad A_i(t)=\int_0^tY_i(v-)\,dv,\qquad
 \bar N_i(t)=\sum_{\sigma\in\{+,-\}}\int_0^tY_i(v-)\,dM_{i,\sigma}(v).
\]
Its compensator is $\lambda_{i,e}A_i$. This counts every
probe when the protocol always keeps room for both outcomes
during testing. A timeout adds all eligible waiting time to
each applicable clock. Quenching and reloading add none.

Specify in advance a rational tilt $s>0$ and a total error budget for rate estimation of $\alpha\in(0,1)$ for at most
$J$ registered pairs. Write
$L_\alpha=\log(2J/\alpha)$. For $A_i(t)>0$ set
\begin{equation}\label{d:vtag:6a}
\Lambda_{i,t}=
\left[
\left(\frac{s\bar N_i(t)-L_\alpha}{(e^s-1)A_i(t)}\right)_+,\,
\frac{s\bar N_i(t)+L_\alpha}{(1-e^{-s})A_i(t)}
\right]\cap\mathcal L_i .
\end{equation}
Here $\mathcal L_i$ is the physical range for the sum,
taken as $[0,\infty)$ in the absence of further information.
Use the full range at zero exposure. With probability at
least $1-\alpha$, \eqref{d:vtag:6a} covers the true sum
simultaneously for all pairs at every time up to regime
change or absorption, under adaptive tests, timeouts,
quenches, retries and stopping. After an unannounced change, estimating the current rate requires the bounds on reachable hybrid laws and the paid monitoring protocol developed below.

Alternatively, retain every completion. For a count $M$
with compensator $C$, define
\[
 I_s(M,L)=\left[
 \frac{(sM-L)_+}{e^s-1},\,
 \frac{sM+L}{1-e^{-s}}
 \right].
\]
Retain the physical rate pairs satisfying
\[
 kA_{i,+}+bA_{i,-}\in I_s(M_{i,+}+M_{i,-},L_\alpha).
\]
Projection onto $k+b$ gives another simultaneous
$1-\alpha$ enclosure. A second construction uses
$L'=\log(4J/\alpha)$ and retains the pairs satisfying
\[
 kA_{i,+}\in I_s(M_{i,+},L'),\qquad
 bA_{i,-}\in I_s(M_{i,-},L').
\]
This gives simultaneous bounds for both rates and hence
for their sum and the ratio $k/(k+b)$, even with unequal
exposures. A channel with zero exposure and zero count
contributes no restriction. Each construction has its own
stated error budget. To combine or choose among them after
inspection, allocate the total error across them in advance.

The controller pays for the chosen records in $\mathsf M$
and stops at finite count, exposure and storage ceilings.
Use an outward enclosure of the union over all counts and
exposures compatible with the paid observations, including
timer rounding and any unobserved guards. The resulting interval may cover the entire physical range. With the two-clock records, multiplying
\eqref{d:vtag:6a} by the mark interval from \eqref{d:vtag:6}
covers $k_{i,e}=\lambda_{i,e}p^s_{i,e}$ except on an event
of probability at most $\alpha+\eta$. Use $[0,1]$ for
the mark probability before the first such completion.

To measure the hazard, the controller pays for a protected test sample called a coupon. A coupon made
of the same vulnerable material can be exposed for a fixed
time $T_h>0$ while the incumbent remains operative. Suppose
the registered coupon has a potential count $N_h$ over that
fixed exposure, with a Poisson distribution of mean $h_eT_h$.
Use its two-sided interval $[h_L,h_U]$ only upon complete
readout, with the full physical range otherwise. This gives
coverage at least $1-\alpha_h$ over attempted histories.
Repeated inspections or coupon selection require their own
simultaneous allocation. With the two-clock estimate
$[k_L,k_U]$, the following bounds then hold with probability
at least $1-\alpha-\eta-\alpha_h$
\begin{equation}\label{d:vtag:6b}
f(k_L,h_U,t)\le f_{i,e}(t)\le f(k_U,h_L,t),
\quad
f(k,h,t)=\int_0^t k e^{-(k+h)s}\,ds .
\end{equation}
For unbounded endpoints, take the infimum and supremum over admissible finite parameters, or the corresponding one-sided limits. Abstain on an empty intersection. The assay times, coupon construction, exposure, sensing, and
memory debits are charged in \eqref{d:vtag:2}. If no protected hazard
measurement or independently justified bound is available,
the controller must retain the full possible range of $h_e$.
\end{lem}
\begin{proof}\label{loc:learning-main-867}
Given the past just before a jump, the productive and
waste intensities are $kY_{i,+}$ and $bY_{i,-}$. Their
integrals give the separate compensators. Since jumps never coincide, the compensator of the total count is the sum of the two compensators.
Predictable restriction of each increment to $Y_i=1$
gives intensity $(k+b)Y_i$ for $\bar N_i$. This calculation
holds on the full physical history even when the controller
observes only part of it.

Consider a constant-rate dwell with total hazard $r$ and marked intensity $a$. Conditional on the history at entry, the expected marked increment by a cut at time $t$ is $\int_0^t a e^{-rv}\,dv$. The expected time enabled up
to the cut or next jump is $\int_0^t e^{-rv}\,dv$.
These formulae account for the probability of no jump. The difference
between increment and integrated intensity therefore has
conditional mean zero. Cut also at every scheduled change
of guard. The memoryless property gives the same calculation
for a dwell already begun at an intermediate observation
time. Summing successive stopped dwells proves the
compensator identity. A finite upper bound on the rates and decision schedules without accumulation points justify truncating
the sum and then removing the truncation.

For any of these unit-jump counts $M$ and its true continuous
compensator $C$, stop both at loss or regime change. For
$z=s,-s$ put $E^z=\exp\{zM-(e^z-1)C\}$. The jump
multiplier is $e^z$ and the continuous drift gives
\[
 dE^z=(e^z-1)E^z_{-}\,(dM-dC).
\]
Thus $E^z$ is a nonnegative local martingale starting at
one, hence a supermartingale by localisation and the conditional form of Fatou's lemma. The probability that it ever reaches $e^L$ is at
most $e^{-L}$ by Ville's inequality. If neither boundary is crossed, solving the two inequalities gives
$C\in I_s(M,L)$. A union bound over $2J$ boundaries for
one count per pair or $4J$ for both channel counts gives
the stated guarantees. Dividing the common-clock bounds
by $A_i>0$ yields \eqref{d:vtag:6a}. Outward unions and
projection preserve inclusion of the true parameters.
Including the mark event increases the error bound by at most $\eta$,
without conditioning on the attained exposure.
For a potential Poisson count $X$ of mean $hT_h$, retain $h\ge0$
when both $\Prob_h(X\le N_h)$ and $\Prob_h(X\ge N_h)$ are at least
$\alpha_h/2$. This includes the endpoints. Under the true parameter
each tail rejects with probability at most $\alpha_h/2$, so the
closed interval has coverage at least $1-\alpha_h$.
Finally $f(k,h,t)$ is nondecreasing in $k$ since both $k/(k+h)$ and $1-e^{-(k+h)t}$ are nondecreasing, with zero success at $k=0$. It is nonincreasing in $h$ by the integral. This proves \eqref{d:vtag:6b}.
\end{proof}

\emph{Why both restrictions matter.}
Give each local counter capacity one, with ample work
and a larger cumulative register. Set $k=.999$, $b=.001$,
$J=s=1$, $\alpha=.05$, and allow all nonnegative total
rates. With no competing losses, start loaded, obtain a
productive mark within one time unit, reload at rate ten
within the next unit without closing the trial, then test
for ten units without a waste mark. This event has probability
$.999(1-e^{-1})(1-e^{-10})e^{-.01}>.62$.
The productive counter was full throughout the last test. Checking only whether the system could afford the work would give one event
and at least ten units of exposure, with upper endpoint
at most $(1+\log 40)/(10(1-e^{-1}))<.742$ for a true
rate of one. Conversely, restricting only time while
retaining all completions adds the uncompensated intensity
$k(Y_{i,+}-Y_i)+b(Y_{i,-}-Y_i)$ to the count.
The two-clock formula is unchanged when both destinations
remain admissible on every loaded test.

An interval can cover the true rate at every inspection and
still be too wide to guide a decision. We therefore ask what
finite resources suffice to make the interval narrow on an
attainable set of histories.

\begin{lem}[Precision after finitely many trials with censored observations]\label{loc:learning-main-944}\label{d:rV10}
Fix one registered pair under a stationary
positive rate $\lambda$ in a finite physical
box $0<\lambda_{\min}\le\lambda\le
\lambda_{\max}<\infty$ and a mark probability
$p^s\in(0,1)$. For every predeclared
rate-width target $\epsilon_\lambda>0$,
mark-width target $\epsilon_p>0$, and
error budgets $\alpha,\eta>0$, there are
a rational tilt $s>0$, a finite maximum
number of paid assay attempts, a finite
per-attempt timeout, finite work and
memory capacity, and positive finite
construction and readout rates for which
the actual timeout--quench--retry protocol
has a positive-probability funded path
ending alive with both \eqref{d:vtag:6a} and \eqref{d:vtag:6}
nonempty and narrower than the respective
targets. Every timeout on other paths
contributes its censored exposure under
\eqref{d:vtag:6a}. The proof avoids conditioning a gamma pivot on completion of the attempts.
\end{lem}
\begin{proof}\label{loc:learning-main-968}
For arbitrary positive error budgets, use $\min\{\alpha,1/2\}$ and
$\min\{\eta,1/2\}$ in the enclosures, so the allocated errors never
exceed the prescribed budgets. Write $\alpha,\eta$ for these allocations.
For observed rate $x=\bar N/A>0$,
the endpoints of \eqref{d:vtag:6a} before intersection with the physical box can be written
\begin{equation}\label{d:vtag:6c}
L_s(x,A)=\left[\frac{sx-L_\alpha/A}{e^s-1}\right]_+,\qquad
U_s(x,A)=\frac{sx+L_\alpha/A}{1-e^{-s}}.
\end{equation}
Uniformly for $x$ in the compact positive
rate box enlarged by a small fixed margin,
$s/(e^s-1)$ and $s/(1-e^{-s})$ both tend
to one as $s\downarrow0$. Choose a
positive rational $s$ so the limiting interval width is below
$\epsilon_\lambda/3$. Next choose a
finite $A_0$ so the two
$L_\alpha/A$ terms contribute less than
another third whenever $A\ge A_0$.
At $x=\lambda$ the raw endpoints straddle $\lambda$
strictly, since $s/(e^s-1)<1<s/(1-e^{-s})$.
Choose $n$ with $n/\lambda_{\max}>A_0$,
$1/(2n)<r_n(\eta)$ and $2r_n(\eta)<\epsilon_p$.
At $A=n/\lambda$ and $\bar N=n$ the raw rate interval
therefore contains the true rate strictly in its interior
and has width below $\epsilon_\lambda$. Intersection with the physical box retains the true rate even if it is an endpoint.
Prescribe a productive count nearest to $np^s$, so the mark
interval also covers its true value.

Allow each local counter to store $n$ marks and reserve
a separate calibration register. Set the timeout above
$1/\lambda_{\min}+1$. On the proposed history all $n$
loaded tests complete in small open time intervals about
$1/\lambda$, with the prescribed marks. By continuity of
\eqref{d:vtag:6c} the intervals can be chosen so that the
rate enclosure over the entire range of resulting
exposures still contains $\lambda$ and meets the width
target, even after sufficiently fine outward rounding.
A single sufficiently fine timer works on the compact
rate box by the strict inequalities and compactness.
The centre $1/\lambda$ describes a possible history.
The controller uses only the declared bounds and observed
times.

Provide enough work for the maximum number of attempts, including loading, possible
quench, readout, timing, computation and storage. Choose
bounded open windows for all required preparation, fuel
and readout reactions, with a deadline beyond their sum
and all test timeouts. On the specified branch the next
required reaction has positive rate at each step, both destinations are admissible before each test and the total rate
of competing losses is bounded. The probability of that
reaction in its window before any competitor is strictly
positive conditional on the preceding steps. Iterating
gives positive probability for the funded history up to
readout. Other histories may require a timed quench and a further attempt.
The coverage bounds of Lemma~\ref{d:rV9} apply over the
whole experiment.
\end{proof}

The same calibration may inform several later decisions. For a response indexed by $i$ and a parameter indexed by $j$, let $h$ denote a perturbation in that parameter. Write $\beta_{ij}^\pm(h)$ for the transfer errors at the two perturbed settings and $M_i$ for the bound on the relevant third derivative. Dividing by the spacing $2h$ amplifies a fixed transfer error, while a wider spacing increases the curvature error. Equation~\eqref{d:vtag:21c} below derives their combined contribution.

\begin{lem}[How uncertainty in the assays affects later estimates]\label{loc:learning-main-1030}\label{d:rV11}
Fix a finite registered calibration catalogue in one
stationary physical law. Each rate cell has a positive
finite rate in a declared compact box and uses the
timed test, quench, and retry protocol of \eqref{d:vtag:6a}.
Each marked outcome cell has positive probability
of being reached and a bounded observable mark.
Suppose the required downstream quantities are
finitely many continuous functions of these
rates and marked-outcome laws, with each
conditional denominator bounded below by a
strictly positive declared constant on the
relevant physical box. Include finite-state
killed-generator values and the finite AFM--VCM
action scores among those quantities. A discrete decision from a score requires a separate check at its threshold. A requested
first derivative additionally uses the paid
nearby intervention cells and certified
curvature allowance of \eqref{d:vtag:21c}. The rate at
one parameter value alone does not identify
its derivative. For arbitrarily precise derivative estimates, require a physically derived transfer family satisfying
\[
\inf_{h>0}
\left\{
\frac{\beta_{ij}^+(h)+\beta_{ij}^-(h)}{2h}
+\frac{M_i h^2}{6}
\right\}=0
\]
for every requested row, taking the infimum over
physically available offsets. Exactly matched aliquots
at arbitrarily small offsets suffice for this bias condition.
If several rows must share an offset, the argument requires one available offset at which all their bias terms are small.

Fix a tolerance $\epsilon>0$ and a permitted finite paid
calibration plan $\pi$. Carry the physical state, observations,
records, remaining work and time from one assay block to the
next. Write $\mu$ for their initial law and $Q_j^\pi$ for the
substochastic kernel of block $j$, including its observations
and removing paths lost to failure or an unmet compulsory
guard. Let $G_\epsilon$ consist of live completed records
whose registered outward intervals cover all the true
requested quantities with widths below $\epsilon$. The
analyst tests coverage. The controller acts only on its
observations. For $m$ blocks put
\[
 D_m=G_\epsilon,\qquad
 D_{j-1}=\{x:Q_j^\pi(x,D_j)>0\},\quad j=m,\ldots,1 .
\]
The plan can then achieve the requested precision simultaneously within its budget with positive probability exactly when
\[
 \mu(D_0)>0
 \quad\Longleftrightarrow\quad
 \mu Q_1^\pi\cdots Q_m^\pi\mathbf1_{G_\epsilon}>0 .
\]
In particular, arbitrarily fine simultaneous precision with
finite resources at each tolerance is equivalent to passing
this test for some admissible finite plan at each
$\epsilon=1/n$, $n\ge1$.

A constructive sufficient condition is that the rate blocks
of Lemma~\ref{d:rV10} and a finite schedule of repeatable
bounded observations admit the following joint execution.
The simultaneous intervals are valid and shrink on accurate potential samples. For each requested precision
the schedule supplies enough such samples with positive
probability of joint accuracy, and the funded physical blocks
preserve their support in the sense detailed below. Direct
measurements of conditional action values suffice even when
the hidden regime parameters are unidentifiable.
\end{lem}
\begin{proof}\label{loc:learning-main-1103}
A block may include retries up to the registered ceilings.
Include the observation history in the state for a
history-dependent rule and pad a permitted early stop by
identity kernels on the stopped record. Set
$f_m=\mathbf1_{G_\epsilon}$ and
$f_{j-1}(x)=\int f_j(y)Q_j^\pi(x,dy)$. Successive conditioning identifies this quantity as the remaining probability of success from $x$. A nonnegative measurable function has positive
integral exactly when its positive set has positive measure,
as follows by taking the union of its level sets
$\{f\ge1/l\}$ over positive integers $l$. Induction therefore
gives $\{f_j>0\}=D_j$ and the asserted equivalence, including
for continuous observations. The sequence $1/n$ suffices by
monotonicity of the width requirement. In a finite fully
observed model the same recursion can retain an admissible command with a successor of positive probability at each step. With hidden states
one common policy must serve all states sharing an observed
history. Maximising separately at those states would give
the controller extra information.

\emph{Choosing the precision.}
For each derivative, first make the displayed bias less
than $\epsilon/8$, or smaller if the derivative feeds a
further continuous map. At that fixed $h$ the sum of
the two response widths divided by $2h$, plus twice
the bias allowance, bounds the derivative width by
\eqref{d:vtag:21c}. If the infimum of this bias allowance
over available spacings is positive, more samples alone
cannot certify arbitrary precision by this estimate.
A strict decision is still possible when the residual
error fits its margin. When several rows must use the
same setting, choose an offset meeting their bounds
jointly. A common deterministic offset may cancel in
the measured difference, so a large upper bound alone does not establish that the estimate is biased.

For finite killed generators $Q,Q'$ the identity
\[
 e^{tQ'}-e^{tQ}=\int_0^t
 e^{(t-v)Q'}(Q'-Q)e^{vQ}\,dv
\]
follows by differentiating the product of the two outer factors and integrating the negative of the derivative. It gives continuity of finite-time values, including first-passage probabilities when an absorbing state records the first hit. Ratios with the stated denominator bound,
finite sums and products preserve continuity. Thus
sufficiently small simultaneous enclosures around the
true primitives give the requested widths by taking
outward bounds on their joint image. Compact boxes permit
uniform choices for continuous maps. Account for the cost of finite-precision arithmetic wherever the enclosure is implemented, leaving a strictly positive margin for rounding. A decision about
a sign additionally needs separation from zero.

\emph{Obtaining the observations.}
Consider bounded potential marks whose conditional means given their preceding
marks equal the registered cell means. Fresh independent
draws within each observable cell suffice. For $J_0$ scalar
streams in $[-V,V]$ and budget $\delta\in(0,1)$, the
two-sided radius after $l$ observations is
\[
 c_l=V\sqrt{2\log(2J_0l(l+1)/\delta)/l}.
\]
Indeed, Hoeffding's conditional inequality bounds the centred exponential
moment of each increment at tilt $z$ by
$\exp(z^2V^2/2)$. Iteration and optimisation in both tails
give failure probability at most
$2\exp(-lc_l^2/(2V^2))$ for each fixed stream and count
when $V>0$. The zero-range case is exact. Summing gives
simultaneous error at most $\delta$, including on every
physically attained prefix. No independence across streams
is used. One may use indicator streams for all entries of a
finite mark law or measure bounded numerators and denominators
directly. For weakly continuous functionals of a law on a compact mark interval, partition the interval into finitely many bins.
For test functions bounded by one with Lipschitz constant
at most one, the difference between two such expectations
is at most twice the mesh plus the sum of the absolute
differences in bin probabilities, by replacing each mark by a bin representative.
This gives shrinking weak enclosures as the mesh and total
probability error decrease. Other observation models need
their own valid precision bounds.

Choose the finite counts so that twice each radius fits
the primitive tolerances. If selection into a cell requires
a qualifying observation, provide enough opportunities
that the total potential probability of count shortages is
less than $1-\delta$. For independent repeated opportunities
of positive fixed success probability this follows from the
binomial lower tail. A union bound then gives a positive probability of adequate counts and accurate observations under the potential sampling law. The sampling law here must describe
potential sequences whose prefixes give the recorded data,
including registered failures. It need not describe the
law conditional on eventual survival.

\emph{Executing the schedule.}
The following local test suffices to establish support. Choose sets $H_j$ of admissible
states after each block, with $\mu(H_0)>0$. They enforce
resources, time, record retention and access to the next
operation. Start with an empty marked record. For a random initial record, require positive mass in $H_0$ above every
measurable set of records of positive initial potential mass.
For a rate block, require that from each relevant state of $H_{j-1}$ there is a positive probability of meeting the duration and mark constraints of Lemma~\ref{d:rV10}, ending in $H_j$.
For a marked block let $P_j$ be the conditional potential
law of its next record given the preceding marked records.
Require that for every relevant entering state $x$ the
measure
\[
 B\longmapsto Q_j^\pi(x,\{y\in H_j:
                  \text{the new record in }y\text{ belongs to }B\})
\]
assigns positive mass to every $B$ of positive $P_j$-mass.
For finite marks it suffices to check each possible next
record separately. This test permits a scheduled terminal
failure of a sacrificial coupon whenever the focal system
can still register it and proceed. The sampling law for
confidence coverage must be verified separately.

Starting with the accurate potential event above, retain at
each marked prefix those records with positive conditional
probability of an accurate completion. From any retained
prefix the next retained set has positive conditional
potential mass by integration. The local test gives
positive live mass for that step. Intervening rate blocks
preserve the prefix and add their specified windows with
positive probability. Backward induction through the
finite schedule, using the positive-integral argument,
now gives $\mu(D_0)>0$. On this branch the intervals enclose the true primitive quantities and therefore also the quantities derived from them.
If this sufficient construction fails, the kernel criterion
still tests the actual schedule.

\emph{Why marginal accessibility is insufficient.}
Consider an irreversible selector which opens either
cell $A$ or cell $B$ with equal probability. Two equal
positive-rate clocks implement the choice. Alternatively, start with the invariant fair mixture of its two latched
states. The accessible cell supplies repeated Bernoulli
marks. Its mean and the other cell's mean can vary
independently in $[1/4,3/4]$. Suppose we want to estimate both means, each with denominator one. Each cell is marginally accessible in this stationary mixture, yet every history leaves one entire interval of width $1/2$ unconstrained.
The registered outward propagation cannot attain width
$.1$ for both, regardless of fuel or duration. A common
rate assay before selection would leave this obstruction
unchanged. Even within a single cell, repeating one latent
fair bit forever gives stationary bounded marks whose
empirical mean stays a distance $1/2$ from the population
mean. Stationarity alone supplies neither the sampling
bound nor a joint execution.
\end{proof}

\begin{lem}[Transfer between different reaction laws]\label{loc:learning-main-1260}\label{d:rV12}
Let $Q_s$ and $Q_p$ be two finite reaction generators on a
common observable state space, including their failure states,
and let $\varphi:\calS\to[0,1]$ be the registered functional
outcome. For a common initial distribution $\nu$ and duration
$t$,
\begin{equation}\label{d:vtag:7}
\left|\nu e^{tQ_s}\varphi-\nu e^{tQ_p}\varphi\right|
\le t\|Q_s-Q_p\|_{\infty\to\infty}.
\end{equation}
Differences in the physical channel rates therefore bound the error from using the staged outcome to predict performance after installation. Without a justified bound on the rate differences, staged evidence alone does not certify post-promotion performance.
\end{lem}
\begin{proof}\label{loc:learning-main-1275}
Duhamel's identity gives
$e^{tQ_s}-e^{tQ_p}
=\int_0^t e^{uQ_s}(Q_s-Q_p)e^{(t-u)Q_p}\,du$.
Each stochastic semigroup has operator norm one in the sup norm.
Multiplication by $\nu$ and $\varphi$, each of norm at most one,
and integration prove \eqref{d:vtag:7}.
\end{proof}

\begin{lem}[How transfer error limits the accuracy of a derivative]\label{loc:learning-main-1284}\label{d:rV13}
For any registered margin
$v:\mathcal S\to[-1,1]$,
stage and target initial laws
$\nu_s,\nu_p$, and finite
generators $Q_s,Q_p$ on the same
absorbing state space, the discrepancy at elapsed time $\Delta$ satisfies
\begin{equation}\label{d:vtag:7c}
\left|
\nu_s e^{\Delta Q_s}v
-\nu_p e^{\Delta Q_p}v
\right|
\le
2\|\nu_s-\nu_p\|_{\rm TV}
+\Delta\|Q_s-Q_p\|_{\infty\to\infty}
=:\beta_v .
\end{equation}
For two-sided derivative coupons,
the resulting fixed contribution to
\eqref{d:vtag:21c} is
$(\beta_v^++\beta_v^-)/(2h)$.
For a gradient component $j$, fix the four nonnegative weights $\omega_k$ of \eqref{d:vtag:32ao}, an available offset $h>0$ and the transfer and curvature allowances. The fixed part of the error radius is the weighted sum on the left of \eqref{d:vtag:7d}. If this sum is at least the required margin $\gamma_j>0$, increasing the count cannot reduce that radius below $\gamma_j$. This limits the uniform certificate based on that margin alone. A particular observed interval can still exclude zero.
Conversely, suppose the physical construction gives an offset for which
\begin{equation}\label{d:vtag:7d}
\sum_k\omega_k
\left\{
\frac{\beta_{kj}^++\beta_{kj}^-}{2h}
+\frac{M_kh^2}{6}
\right\}
<\tfrac12\gamma_j
\end{equation}
for a true component magnitude
$|g_j^\star|\ge\gamma_j>0$.
Then a finite paid count suffices to bring the sampling
term of \eqref{d:vtag:32ao} below the remaining half and
ensure sign agreement whenever the intervals cover the true values. To certify the sign
from the observed interval itself, take the total error
below $\gamma_j/2$, which is possible by the strict inequality in \eqref{d:vtag:7d}.
These bounds use all four margin rows. Attainment of the
joint counts is the separate question in Lemma~\ref{d:rV11}.
\end{lem}
\begin{proof}\label{loc:learning-main-1330}
Add and subtract
$\nu_p e^{\Delta Q_s}v$.
The first difference is at most
$2\|\nu_s-\nu_p\|_{\rm TV}$
for a function in $[-1,1]$.
Duhamel's identity and substochastic
contraction bound the second by
$\Delta\|Q_s-Q_p\|_{\infty\to\infty}$.
The derivative statement is the
two-sided difference quotient of
these separate allowances, followed
by the triangle inequality in
\eqref{d:vtag:32ao}. Each sampling allowance enters with a nonnegative weight, so at every count the total radius is at least the fixed sum in \eqref{d:vtag:7d}. At fixed $h$ the sampling radii in \eqref{d:vtag:21c} tend to zero with the paid counts. If the total
bound is $a<\gamma_j$, the estimated sign agrees with
the true sign on coverage. If $2a<\gamma_j$, then
$|\widehat g_j|\ge\gamma_j-a>a$, so even the observable
interval of radius $a$ excludes zero. Increasing counts
leaves the physical and curvature terms unchanged.
\end{proof}

A paired test presents a further difficulty. The environment can change during either arm, and each controller can act at its own deadlines. Placing both histories on the same time axis lets us bound each of these effects separately.

\begin{lem}[Paired transfer through a changing physical law]\label{loc:learning-main-1354}\label{d:rV14}
For each arm of the paired assay $a\in\{0,1\}$, put
stage and target laws on one finite augmented
state space containing the absorbing failure
state, controller phase, hidden mode, work,
and observation registers. Let their
post-preparation initial distributions be
$\nu_s^a,\nu_p^a$ and their bounded, measurable,
possibly time-inhomogeneous generators on
$[0,H]$ be $Q_s^a(u),Q_p^a(u)$.
Include a finite registered list of deterministic
deadline or controller jumps as kernels
$K_{s,\ell}^a,K_{p,\ell}^a$ at the union of their jump times, inserting the identity where
one law has no jump. Use the
same signed outcome $v_k\in[-1,1]$ in both
laws. If $D$ is the difference between
the two normalised stage outcomes and
$\Delta$ the difference between the two
normalised target means, then
\begin{equation}\label{d:vtag:7e}
\begin{aligned}
\mathcal B_a
&=\|\nu_s^a-\nu_p^a\|_{\rm TV}\\
&\quad+\frac12\int_0^H
\|Q_s^a(u)-Q_p^a(u)\|_{\infty\to\infty}\,du\\
&\quad+\frac12\sum_\ell
\|K_{s,\ell}^a-K_{p,\ell}^a\|_{\infty\to\infty},\\
|\Expect_sD-\Delta|
&\le\beta^{\rm pair}
:=\min\{2,\mathcal B_0+\mathcal B_1\}.
\end{aligned}
\end{equation}
The generators and deterministic kernels together
include each arm's actual sensing, computation,
memory, action, and work debits.
The same one-arm calculation supplies
$2\mathcal B_a$ as a signed-margin transfer
allowance for each $+h$ or $-h$ derivative
coupon. Substituting those two allowances
in \eqref{d:vtag:21c} retains the physical bias floor
under changing laws.
If the next target may follow any generator path
in a set of laws reachable from the paid history, bounded by the enclosure
$\mathfrak Q_t^{\rm reach}$, take the supremum
of the right side of \eqref{d:vtag:7e} over that enclosure,
including undetected switches. Use this
allowance to widen every previously collected
pair's transfer term at the new decision epoch.
Reducing this allowance requires evidence for a tighter enclosure or a new paid calibration block.

With no justified
outer enclosure, the safe default
$\beta^{\rm pair}=2$ cannot certify positive
admission via \eqref{d:vtag:32d}. Likewise, VCM must abstain if release requires $\bar\beta\le1$.
For a release e-process, this numerical
transfer bound alone does not establish a
stable null across an unannounced switch.
Its conditional-mean premise must hold
predictably at every pair, or the episode
must use the separate switch-error accounting
of \eqref{d:vtag:32al}--\eqref{d:vtag:32am} or be closed and restarted
after a paid detection.
\end{lem}
\begin{proof}\label{loc:learning-main-1421}
On each continuous segment $[s,t]$, the
two-parameter variation-of-constants identity gives
\[
U_s^a(s,t)-U_p^a(s,t)
=\int_s^t U_s^a(s,u)
(Q_s^a(u)-Q_p^a(u))U_p^a(u,t)\,du .
\]
Telescoping the product of these segments
and the registered deadline kernels adds
their respective operator-norm differences.
All factors, including failure, contract the
sup norm. The difference in the two expected signed outcomes is therefore bounded by $2\mathcal B_a$, including the
initial total variation, the generator integral
and the deadline kernel terms in \eqref{d:vtag:7e}. Normalising $Y_k=(v_k+1)/2$
divides this arm bound by two. The
triangle inequality across intact and
ablated arms gives the displayed sum.
Both $\Expect_s D$ and $\Delta$ lie in $[-1,1]$,
so their absolute difference is at
most two, justifying the cap.
Taking a supremum over every physically
reachable path preserves the bound.
Discarding paths with undetected switches could invalidate it.
To see why both arms matter, observe that stage means
$(Y^1,Y^0)=(1,0)$ and target means
$(1,1)$ match perfectly in the intact
arm while changing the paired effect
from one to zero.
\end{proof}

\begin{thm}[Shared-barrier kinetic transfer]\label{loc:learning-main-1454}\label{d:rV15}
Fix a candidate and regime in which a paid stage assay
and the indispensable post-promotion reaction have
Arrhenius-form rates
$k_s=\nu e^{-\beta B_s}$ and
$k_p=\nu e^{-\beta B_p}$, with the same measured
attempt frequency $\nu>0$, inverse-temperature
factor $\beta>0$, and an independently justified
barrier-coupling bound
$|B_s-B_p|\le\epsilon_B$.
Then
\begin{equation}\label{d:vtag:7a}
e^{-\beta\epsilon_B}k_s
\le k_p\le
e^{\beta\epsilon_B}k_s.
\end{equation}
If the paid stage-rate calibration gives
$k_s\in[k_s^-,k_s^+]$ and the paid post-damage
calibration gives $h\in[h^-,h^+]$ with
$0\le h^-\le h^+$, intersect the stage interval with the
nonnegative half-line. For $t\ge0$ write
$F(k,h,t)=k(1-e^{-(k+h)t})/(k+h)$, with $F(0,0,t)=0$ by continuity, since $0\le F(k,h,t)\le kt$.
In the continuously enabled local race of \eqref{d:vtag:4}, let
$h$ include all competing loss rates. The probability of the
productive post-promotion reaction before loss and by $t$
then lies in the observable interval
\begin{equation}\label{d:vtag:7b}
F(e^{-\beta\epsilon_B}k_s^-,h^+,t)
\le F(k_p,h,t)\le
F(e^{\beta\epsilon_B}k_s^+,h^-,t).
\end{equation}
For two candidate rates in the same regime,
the stage ordering is guaranteed to survive
promotion whenever
$k_{s,H}^-/k_{s,L}^+>e^{2\beta\epsilon_B}$.
The bound does not presume identical assay
and operating chemistry. The bound on the barrier difference must be established independently of the transfer outcome.
\end{thm}
\begin{proof}\label{loc:learning-main-1492}
The rate ratio is
$k_p/k_s=e^{-\beta(B_p-B_s)}$,
which proves \eqref{d:vtag:7a}. The race success
$F(k,h,t)$ increases in $k$ and decreases
in $h$, so interval propagation proves
\eqref{d:vtag:7b}. For the ordering assertion, the smallest admissible rate after promotion for the higher-ranked candidate is
$e^{-\beta\epsilon_B}k_{s,H}^-$ and
the largest admissible rate for the lower-ranked candidate is $e^{\beta\epsilon_B}k_{s,L}^+$.
The stated ratio makes the first strictly
larger than the second.
\end{proof}

\subsubsection{A catalytic example from trial to replacement}\label{d:sec:race}
Relabel the two catalytic types $0$ and $1$. Consider an incumbent of type $0$ and a paid, preloaded spare of type $1$ in a single compartment. Removing the spare leaves an old
repair path. Removing the sole active token breaches the compartment.
By Theorem~\ref{d:rV7}, promotion reverses the deletion test for
service, while renewed readiness still requires a rebuild by the
new bearer. Without a rebuild channel, a first transfer can occur
without another trial.

Take two equally likely regimes $e=0,1$. Set $k_{i,e}=3$ for a
match $i=e$ and $k_{i,e}=1/3$ otherwise. Use the funded races of
Theorem~\ref{d:rV18}, with each phase lasting one time unit. Let the trial
waste rate and all post-decision loss rates be one, and let the
independent holding loss rate during the trial be $.05$.
Discard, closure and switching each have rate three, and
apparatus renewal has rate two. Thus
\[
 u_e=F(k_{1,e},1,1),\qquad v_{i,e}=\alpha_i F(k_{i,e},1,1),
 \qquad
 \alpha_0=F(3,1,1)^2,\quad
 \alpha_1=F(3,1,1)F(2,1,1).
\]
Here $u_e$ is the productive mark probability given no holding
loss and $v_{i,e}$ is the probability of finishing the duty and
the required clean-up on route $i$. The transfer calculation
\eqref{d:vtag:5} applies because the same catalytic rate governs
the assay and the duty. The productive probabilities are about
$.1841$ and $.7363$ in regimes $0$ and $1$. By \eqref{d:vtag:12},
switching only on a productive mark succeeds with probability
$.2952$ to four decimals, compared with $.2495$ for immediate
commitment to the better untested route, here keeping type $0$.
The test therefore improves the probability of success even though switching reduces the probability of completing clean-up. Only the successful switch branch
can contribute to a count of assessed handoffs.

\subsection{The first return to readiness}

The preceding example gives a probability for one trial. Repeated trials depend on the precise state in which each trial leaves the apparatus. We therefore specify the return kernel of Theorem~\ref{rV16} for the full system, including any learning that persists.

Let $\mathcal{R}$ be the set of idle ready states with an operative
constructor, renewed apparatus, cleared per-cycle test
counters, no staged candidate, and enough
work to initiate a new construction attempt through an enabled copy channel. Let $\mathcal{T}$ contain
the nonabsorbing states traversed during one challenged attempt.
Augment the physical state by the finite controller phase and
context, including the elapsed time on any clock with a deterministic deadline.
This makes all reaction, observation, and policy choices
Markov without giving the controller the hidden regime.
The physical coordinates are finite during a dwell, but
$\theta$, AFM sketches, or model weights may be continuous.
Use right-continuous paths, bounded rates and a measurable stationary internal policy with no accumulation of decision times. Carry every remaining deterministic delay and retain any pending random clock state needed for its conditional law. The process restarts at a stopping time from this augmented state, by the memoryless property on each exponential dwell and the fresh conditional draws at later transitions. This strong Markov description need not admit a finite matrix representation.

In Theorem~\ref{rV16}, the successful first-arrival kernel $K_D$ requires the assessed transfer and the successor's own restoration before failure by $D$. For a finite homogeneous continuous-time chain with paid initiation kernel $L$ into the attempt, a common remaining horizon $D$ after initiation and returns by jumps, write $T$ for the killed transient generator and $B$ for the rates of tagged first arrivals. An untagged first return also terminates the process. In this notation,
\begin{equation}\label{d:vtag:8}
 K_D=L\int_0^D e^{tT}B\,dt,\qquad q_D=K_D\one .
\end{equation}
For $N$ consecutive handoffs from $\mu$, the tail and its sum are
\begin{equation}\label{d:vtag:9}
 \Prob_\mu(N\ge n)=\mu K_D^n\one,\qquad
 \Expect_\mu[N]=\sum_{n\ge1}\mu K_D^n\one .
\end{equation}
Use the full hitting distribution on a continuous learning state and ordered products under varying challenge laws.

The matrix expression in \eqref{d:vtag:8} applies to a
homogeneous transient phase with jump arrivals. Deterministic
checks, including ties at the deadline, use the actual first-entry law. Start the pending phase on launch to exclude a
spurious immediate return. Retain all state needed to restart,
including any remaining timer and paid controller memory.
Conditioning on the state at that first entry gives the product in
\eqref{d:vtag:9} by induction. Summing the nonnegative
tail indicators proves the expectation formula even for
an infinite expectation. When $\rho(K_D)<1$ on the
reachable part, geometric summation gives
$\mu K_D(I-K_D)^{-1}\one$. If $c$ is the column of mean
debits through one attempt, including its failed branches,
the mean debit for at most $m$ attempts is
$\sum_{j=0}^{m-1}\mu K_D^j c$. The next attempt is paid
after the preceding successes, before its own outcome.

\begin{prop}[A regime permitting repeated internal renewal]\label{loc:learning-main-1572}\label{d:rV17}
There are finite choices of reserves, rates and deadlines in \eqref{d:vtag:1} for which an initially ready compartment can complete any finite number of assessed, internally renewed handoffs with positive probability. More generally, an enabled ordered path of positive probability to a tagged first return contributes to $K_D$. For a fixed finite return matrix and initial law $\mu$, the probability in \eqref{d:vtag:9} is positive for every finite $n$ exactly when the graph of positive entries has a directed cycle reachable from the support of $\mu$. The vertices are full ready states.
\end{prop}
\begin{proof}\label{loc:learning-main-1575}
For the construction, use two types, each copying the other, with positive build, load, promotion, repair, fuel and rebuild rates and finite competing hazards. Use the two regimes above with independent fair draws between challenges. Keep the parameters fixed. In either orientation pay for copying, loading and the timed one-shot probe. Maintain the old service throughout testing and permit promotion only on a registered productive mark. This mark is informative because $F(k_H,b,\tau)>F(k_L,b,\tau)$ for $\tau>0$. On the selected service branch, require an actual damage demand that enables repair. Require the new bearer to perform the indispensable catalytic reaction by the service deadline, with a paid work allowance for that reaction. Keep its latch until service is checked. The incumbent retains its own fuel and repair path during staging. Allow enough time and work under the old duty for disposal if needed, trial closure and recharging. Require positive rates for the necessary operations both with and without the spare. On the selected branch the candidate matches the new regime, the test is productive, promotion occurs and the successor delivers service. All operations up to this point use a finite number of packets and bounded registers.

Let $g=r_a+r_{\rm erase}$. Choose $W-g$ to cover in either orientation the total debits through service, readout and monitor activation, including all timer, record and command charges and a reserve for closing the old trial on the ablation branch. Start at stock $W-g$. While $a=0$ the installed constructor still admits fuel. Use the paid readout and count inputs back to $W$, with capacity for $W$ jumps. Then initiate the rebuild at the new bearer's positive rate. Include the reset of the attempt timer and service latch in the prepaid operations and clear them on rebuild. Its debit $g$ includes the prescribed erasure. Use an empty test slot, cleared trial counters and a reusable readout register, with no pending work at return. The commanded reactions need no additional actuation debit in this example. Issuing the build command immediately sets the pending phase. The attempt includes the waiting time, any competing reactions and the build itself. After the build the occupied slot and then the consumed apparatus prevent an earlier return. The phase returns to idle on the final rebuild. Rebuilding leaves a stock of $W-g$ and the opposite constructor, ready for the same procedure with the roles exchanged.

Choose fixed finite windows with slack for the two orientations, including the timed assay, service check, monitored refill and final rebuild. For any required jump of rate at least $\lambda>0$ with total rate at most $R$ before and after the jump, the probability of just that jump in a slot of duration $s$ is at least $\lambda s e^{-Rs}$. Suppressing competing jumps over a finite wait also has positive probability. Thus we can require no unsolicited damage, loss or extra input, admitting the specified fuel jumps during refill. The selected events have positive joint probability up to a common finite deadline $D$. Use relative challenge clocks, with no pending deadline at return. Only finitely many register values occur at the resulting return epochs, and no new training or outside reset is required. Induction therefore gives the asserted positive probabilities.

For a finite matrix the expansion of $\mu K_D^n\one$ sums nonnegative path weights. A reachable cycle supplies walks of every length by taking prefixes of successive traversals. Conversely, a walk of positive weight and length at least the number of vertices repeats a vertex. A single feasible sequence establishes feasibility only for its prefixes. For example, use the same paid procedure with successive distinct copies $1\to2\to3\to4$ and let type four copy only a fifth type whose promotion rate is zero. The first three handoffs have positive probability and the fourth is impossible. In general state spaces, apply \eqref{d:vtag:9} directly, or its ordered version. A positive return distribution need not charge any single point. Positivity at each finite length gives no assurance of perpetual continuation.
\end{proof}

\subsection{When the benefit of a probe exceeds its cost}

We now derive the catalytic comparison used in
Section~\ref{d:sec:race}. Both policies start from the
same individual, a paid staged candidate, the same work reserve,
and the same environmental prior. No offspring selection occurs.
The comparator receives no test result, but may use every
precommitment action available without that observation.

\begin{thm}[The advantage of a single probe after accounting for its cost]\label{loc:learning-main-1594}\label{d:rV18}
Let $E\in\{0,1\}$ be equiprobable and hidden. The incumbent
type $0$ has catalytic rate $k_H$ in regime $0$ and $k_L$ in
regime $1$. Staged type $1$ has the opposite rates, with
$k_H>k_L>0$. Both are physically present under both policies
before the challenge. One substrate is already loaded and paid
for at the common starting state. A stage assay of type $1$ has
productive rate $k_{1,e}$ and waste rate $b>0$. We observe it for
a fixed duration $\tau>0$. An independent combined hazard $h_T\ge0$
represents incumbent, candidate, or apparatus loss during that
interval. Any such loss aborts the attempted handoff. Let $u_e$
be the probability of a productive stage mark by $\tau$
conditional on no such loss. Integration of the productive intensity gives
\begin{equation}\label{d:vtag:10}
u_e=\frac{k_{1,e}}{k_{1,e}+b}
     \bigl(1-e^{-(k_{1,e}+b)\tau}\bigr).
\end{equation}
The CR policy promotes type $1$ on a productive mark and keeps
type $0$ otherwise, deciding at time $\tau$. The same two post-decision routes are available to a no-test comparator that can
commit immediately. Its entire permitted precommitment history,
including timing, survival, resource readings and private
randomness, has the same law in both regimes. Waiting offers no
improvement in either route and incurs the same holding hazard. Write
$F(r,h,t)=r(1-e^{-(r+h)t})/(r+h)$. Each route requires its indispensable catalytic reaction to occur against damage hazard
$h_P>0$ by deadline $t_P$. The keep route subsequently pays for
candidate discard at rate $\delta^{\rm act}>0$ against loss
hazard $h_D>0$ by $t_D$, then closes the trial record at rate
$\gamma_{\rm close}>0$ against hazard $h_C>0$ by $t_C$.
The promotion route first pays for the actual role-switch
reaction at rate $\zeta>0$ against hazard $h_S>0$ by $t_S$.
After its catalytic reaction it renews the apparatus at rate
$\gamma_1>0$ against hazard $h_A>0$ by $t_A$.
All rates are the enabled rates of \eqref{d:vtag:1} with the stated
phase-specific competing failure channels and positive phase
deadlines. Each phase starts fresh clocks at the indicated rates.
Every debit is affordable on the successful path. A loaded pocket
left at timeout remains blocked until cleared. Here discard
or promotion clears any residual substrate at its declared
cost, with the same rates whether or not substrate remains.
A separate risky quench, if required, would enter the
corresponding continuation factor. Put
\begin{equation}\label{d:vtag:11}
\begin{aligned}
\alpha_0&=F(\delta^{\rm act},h_D,t_D)
 F(\gamma_{\rm close},h_C,t_C),\\
\alpha_1&=F(\zeta,h_S,t_S)F(\gamma_1,h_A,t_A),\\
v_{i,e}&=\alpha_i F(k_{i,e},h_P,t_P).
\end{aligned}
\end{equation}
Success here means completing the indispensable catalytic duty
and the chosen route's remaining operations by their deadlines,
without loss. Retaining the incumbent, discarding the spare and
closing the record after service counts as success. Only the
promotion route can meet the assessed transfer requirement
of \eqref{d:vtag:8}. For the event of completing both the duty and the clean-up, the exact
probabilities for CR and the best no-test policy are
\begin{equation}\label{d:vtag:12}
\begin{split}
P_{\mathrm{CR}}
 &=\frac{e^{-h_T\tau}}2
 \sum_{e=0}^1
 \bigl[u_e v_{1,e}+(1-u_e)v_{0,e}\bigr],\\
P_{\mathrm{no\ test}}
 &=\max_{i\in\{0,1\}}\frac12\sum_{e=0}^1 v_{i,e}.
\end{split}
\end{equation}
Write $v_H=F(k_H,h_P,t_P)$,
$v_L=F(k_L,h_P,t_P)$,
$u_H=u_1$, and $u_L=u_0$.
Then $v_H>v_L$, $u_H>u_L$, and the CR policy has a
strict advantage exactly when
\begin{equation}\label{d:vtag:13}
e^{-h_T\tau}
\left[
\alpha_0\bigl((1-u_L)v_H+(1-u_H)v_L\bigr)
+\alpha_1\bigl(u_Lv_L+u_Hv_H\bigr)
\right]
>
\max\{\alpha_0,\alpha_1\}(v_H+v_L).
\end{equation}
The parameter region satisfying \eqref{d:vtag:13} is open and nonempty for
finite positive rates and a finite fully funded trial.
\end{thm}
\begin{proof}\label{loc:learning-main-1669}
The first-arrival density in the stage assay gives \eqref{d:vtag:10}.
Independent loss through the fixed decision time
contributes $e^{-h_T\tau}$. Both post-decision routes consist of paid races. Their success probabilities are those in \eqref{d:vtag:11}, obtained by applying \eqref{d:vtag:4} at each stage.
Conditioning on $E$ and the observed mark gives the first
line of \eqref{d:vtag:12}. A no-test policy has no information about
$E$ and gains nothing by randomising between the two
commitment actions. The best success probability is the
second line of \eqref{d:vtag:12}. Unused assay work does not affect
either post-decision rate while the common finite reserve
remains above all reaction guards. Without another
informative observation, delaying a no-test choice
incurs the independent loss hazard and cannot help.

Substituting the four values from \eqref{d:vtag:11} into \eqref{d:vtag:12} gives
\eqref{d:vtag:13}. The common factor $1/2$ cancels.
The functions $k\mapsto F(k,h_P,t_P)$ and
$k\mapsto k(1-e^{-(k+b)\tau})/(k+b)$ are strictly increasing.
For fixed $\alpha_0,\alpha_1>0$, let $k_H$ grow and
$k_L$ decrease towards zero, keeping all chosen rates
finite and positive. Then $u_H,v_H\to1$ and
$u_L,v_L\to0$. At $h_T=0$, the left side of \eqref{d:vtag:13}
tends to $\alpha_0+\alpha_1$, strictly greater than
the right side's limit $\max\{\alpha_0,\alpha_1\}$.
Continuity gives a nonempty open region of finite
positive $k_H,k_L,h_T$ and the other phase rates
with the same strict inequality. Choose a finite
initial reserve above the total debit on every successful route
and positive fuel input. This pays
for the stage test and all post-decision operations.
\end{proof}

\subsection{Two regimes, information bounds and virtual trials}

The conditional calculation in Theorem~\ref{d:rV18} separates the price of a CR assay from its effect on service. Evaluating the resulting products requires the individual event probabilities. The kinetic and first-passage calculations supply them for the reaction classes considered above.

\begin{prop}[Two regimes and the absence of a safe trial]\label{loc:learning-main-1707}\label{d:rV19}
Let $E\in\{0,1\}$ be equiprobable, let only candidate $C_E$
work after a specified deadline, and suppose no
permitted precommitment history without a staged test contains
information about $E$. Any no-test commitment $A$ based
only on the permitted precommitment history satisfies
$\Prob(A=E)=1/2$. Suppose a protected test gives
$Y$ with $\Prob(Y=E\mid E)=1-\varepsilon$,
$0\le\varepsilon<1/2$, and the promoted choice is $C_Y$.
If adequate funding and timing are already verified and
incumbent survival $S(\tau)$ and the probability $q$
of renewal conditional on survival and correct installation
are invariant over $E$ and the test error, then
\begin{equation}\label{d:vtag:13a}
P_{\rm rehearse}=S(\tau)q(1-\varepsilon).
\end{equation}
Against a no-test comparator with factors $S(0),q_0$,
the exact crossover is
$S(\tau)q(1-\varepsilon)>S(0)q_0/2$.
If every informative test first destroys the sole incumbent
route and a wrong installed candidate destroys the
individual before the readout can change the choice,
the probability of a successful transition by the same individual cannot exceed $1/2$ before common survival and renewal
factors. This last assertion does not apply when a
reversible trial, backup route, informative cue, or
calibrated predictor is available.
\end{prop}
\begin{proof}\label{loc:learning-main-1735}
For any commitment $A$ independent of $E$,
$\Prob(A=E)=\sum_a\Prob(A=a)\Prob(E=a)=1/2$.
The test selects the correct type with probability
$1-\varepsilon$. The stipulated independence
permits multiplication by $S(\tau)$ and $q$.
A fatal wrong choice that precedes the readout
cannot be changed by later information, proving
the no-safe-trial statement.
\end{proof}

\begin{prop}[Information and the time available for a candidate]\label{loc:learning-main-1746}\label{d:rV20}
For a finite regime set, candidate set $A$, registered
readout $Y$, and conditional full-continuity value
$V(e,a)$, the value of the information before funding
and test hazards is
\begin{equation}\label{d:vtag:13b}
\sum_y\Prob(y)\max_a\sum_e\Prob(e\mid y)V(e,a)
-\max_a\sum_e\Prob(e)V(e,a)\ge0 .
\end{equation}
Sum over reports of positive probability. For a continuous readout, integrate the posterior maximum against the report
law, using conditional probabilities defined almost surely.
The gain is strictly positive exactly when some fixed
prior maximiser is strictly suboptimal under the posterior
on a set of positive report probability.

Separately, suppose pairs of testable successors
arrive at Poisson rate $\lambda>0$, incumbent
failure has independent constant hazard $h$,
a test takes fixed duration $\tau<D$, and
correct selection and successor renewal have
independent constant factors $1-\varepsilon$
and $q$. Then the CR probability for the candidate window is
\begin{equation}\label{d:vtag:13c}
P_{\rm window}=
q(1-\varepsilon)e^{-h\tau}
\frac{\lambda}{\lambda+h}
\bigl(1-e^{-(\lambda+h)(D-\tau)}\bigr).
\end{equation}
\end{prop}
\begin{proof}\label{loc:learning-main-1773}
For \eqref{d:vtag:13b}, choose any prior maximiser $a_0$.
Subtract its posterior value at every report. The resulting
differences are nonnegative, and their mean equals the
displayed gain by total expectation. Strict positivity thus
requires a strictly positive difference on a set of positive
mass. Breaking a tie differently leaves the value unchanged. For
\eqref{d:vtag:13c}, the density of the first pair's arrival at $t$
before incumbent failure is
$\lambda e^{-(\lambda+h)t}$.
The incumbent must survive for a further
$\tau$, and the independent correctness and
renewal factors apply. Integrating over
$0\le t\le D-\tau$ proves the formula.
\end{proof}

\begin{prop}[When a prediction can replace a material test]\label{loc:learning-main-1789}\label{d:rV21}
Under the independent constant-hazard comparison for CR, if a material route has latency
$\tau_p$, additional loss probability $\delta_p$,
decision error $\varepsilon_p$, and renewal
factor $q$, while a model route has the analogous
$\tau_m,\delta_m,\varepsilon_m,q$, then
\begin{equation}\label{d:vtag:13d}
P_p=e^{-h\tau_p}(1-\delta_p)(1-\varepsilon_p)q,
\quad
P_m=e^{-h\tau_m}(1-\delta_m)(1-\varepsilon_m)q .
\end{equation}
Prediction is preferable in this comparison
only when $P_m>P_p$ and its acquisition, upkeep,
inference, and installation debits are physically
funded. The bounds on each candidate error must be
derived from paid observations such as \eqref{d:vtag:14}--\eqref{d:vtag:17}.

Let $E$ be a future challenge, $H$ a physically
acquired history, and $M$ an internal model state
constructed from $H$ and internal randomness
conditionally independent of $E$ given $H$. Then
\begin{equation}\label{d:vtag:13e}
E\longrightarrow H\longrightarrow M,
\qquad I(M;E)\le I(H;E).
\end{equation}
\end{prop}
\begin{proof}\label{loc:learning-main-1815}
The first display follows by multiplication of
the independent survival, decision, extra-loss,
and renewal factors. Feasibility also requires a separate check that the system can pay for each operation.
For \eqref{d:vtag:13e},
$\Prob(M\mid H,E)=\Prob(M\mid H)$ by the
construction rule. The data-processing inequality
for this Markov chain proves the bound. If
$I(H;E)=0$, then $I(M;E)=0$.
\end{proof}

\section{Predicting a change in the operating law}\label{d:block:6}
By predicting the outcome of a material trial, a controller may avoid the need to run it. To measure the saving, count the cost of training the predictor, detecting a loss of calibration and acquiring fresh evidence. Unannounced changes in the operating law let us distinguish the value of a stored observation from the benefit of changing the action.

\subsection{Learning from past trials}

The controller uses assay observations to learn a table of candidate responses for each observable context. It has no access to the hidden regime, future outcomes or free labels. Storing and reading the table incur the learning costs in \eqref{d:vtag:2}. Let
$j=(z,i)$ range over a finite set of $J$ pairs of observable cues and candidates. At a paid assay time $s$, the observed mark
$Z_{j,s}\in\{0,1\}$ has conditional mean $p_{j,s}$ under the
physical generator. The action and assay time are predictable
from the individual's observable history.

The two-cue learner acquires this table by a fixed procedure. On observing cue $z$,
the incumbent builds candidate type $1$ if necessary, waits for the finite-rate substrate-loading reaction and pays for it, and runs its staged
assay for duration $\tau$. The recorded bit is one exactly when a
productive probe occurs by that deadline. A waste event or no
probe gives zero. If substrate remains at the deadline, the incumbent pays for a finite-rate quench before continuing.
It then executes a memory-write transaction of cost $r_M>0$ and
rate $\omega_M>0$, storing $(z,Z)$ in its bounded $\mathsf M$.
A bounded latch in the controller holds the outcome until the write completes. After $n$
completed records for each cue, a paid comparison and write
transaction stores the one-bit ordering. The augmented process includes all waits, memory transactions and failure clocks, with a timed phase for each deterministic shutter. A failure or an unaffordable operation prevents acquisition. The accuracy of the resulting predictor depends on the observations the controller could afford to record.

\begin{thm}[Uniform predictor validity under selection and drift]\label{loc:learning-main-1860}\label{d:rV22}
Index the paid sampling opportunities in chronological order by
the positive integers, with a fixed order for ties. For each of $J$ assay pairs let $p_{j,s}$ denote the conditional mean of its binary mark at physical time $s$, given the preceding history and that a mark is scored. Use the specified ordering to distinguish simultaneous times. For each
start index $a\ge1$ and pair $j$, let $s_1,\ldots,s_n$ be the
physical times of its first $n$ recorded assays from opportunity $a$ onwards, in that order. A window starting at any real time
uses the index of the first opportunity at or after that time.
If no opportunity remains, there is no new sample. The index determines the start-dependent contribution to the radius, and the physical times determine the drift allowance. Set
$\widehat p_{j,a,n}=n^{-1}\sum_{\ell=1}^nZ_{j,s_\ell}$
and write $r_{a,n}(\eta)$ for the confidence radius at error level $0<\eta<1$, defined by
\begin{equation}\label{d:vtag:14}
r_{a,n}(\eta)=
\sqrt{\frac{\log(2J\,a(a+1)n(n+1)/\eta)}{2n}}.
\end{equation}
With probability at least $1-\eta$, simultaneously for all
$j,a,n$ whose assays are physically completed,
\begin{equation}\label{d:vtag:15}
\left|
\widehat p_{j,a,n}
-\frac1n\sum_{\ell=1}^np_{j,s_\ell}
\right|\le r_{a,n}(\eta).
\end{equation}
At a later decision time $t>s_n$, suppose the same physical
reaction law supplies rate-change bounds
$|p_{j,s_\ell}-p_{j,t}|\le D_j(s_\ell,t)$.
Then on the same event,
\begin{equation}\label{d:vtag:16}
|\widehat p_{j,a,n}-p_{j,t}|
\le r_{a,n}(\eta)
  +\frac1n\sum_{\ell=1}^nD_j(s_\ell,t).
\end{equation}
For a fixed assay duration $\Delta_j$ and a common outcome
observable $\varphi$ taking values in $[0,1]$, let $\nu_{j,s}$
and $Q_{j,s}$ denote the initial law and generator of the assay
at time $s$, and similarly at $t$. When $p_{j,i}=\nu_{j,i}e^{\Delta_j Q_{j,i}}\varphi$ at $i=s,t$, one valid physical bound is
\begin{equation}\label{d:vtag:17}
D_j(s,t)=
\min\left\{1,\,
\|\nu_{j,s}-\nu_{j,t}\|_{\rm TV}
+\Delta_j
\|Q_{j,s}-Q_{j,t}\|_{\infty\to\infty}
\right\}.
\end{equation}
If recording depends on the outcome, apply the same bound on the augmented process separately to the indicators of recording a one and of recording a zero. Write $d$ for the larger discrepancy bound and $c_s,c_t>0$ for the recording probabilities. In this case one can use $\min\{1,d/\max(c_s,c_t)\}$ for the conditional means, substituting a certified positive lower bound for the denominator when necessary.

The controller may select the window start $a$, candidate,
and stopping count from its data. The simultaneous event
still applies. If it has no physically justified bound on
the current rate change, its predictive interval is $[0,1]$
and cannot justify replacing a trial with a prediction.
\end{thm}
\begin{proof}\label{loc:learning-main-1902}
Fix an integer start $a$ and pair $j$. For an attempted observation
with mark $Z$, let $K$ indicate a scored record in the selected
stream. The stated conditional mean $p$ is the mean among scored
records given the preceding history $\mathcal F$, so
$\E[K(Z-p)\mid\mathcal F]=0$. The choice of pair and the restriction to indices at least $a$ are predictable. By the
conditional Hoeffding bound, for real $\theta$ the factor
$\exp\{K[\theta(Z-p)-\theta^2/8]\}$ has conditional expectation
at most one. Multiply these factors and stop at the $n$th record,
first truncating at a finite attempt count. Taking $\theta=\pm4r$
and then removing the truncation gives
\[
 \Prob\left\{n\text{ reached},\
 \left|\sum_{\ell=1}^n(Z_{j,s_\ell}-p_{j,s_\ell})\right|>nr\right\}
 \le 2e^{-2nr^2}.
\]
If interruption merely ends a potential sequence of draws, one
may equivalently bound its deviations and intersect with completion.
At $r=r_{a,n}(\eta)$ the right side is
$\eta/[J\,a(a+1)n(n+1)]$. Both sums over positive integers
telescope, giving total error at most $\eta$ across $j,a,n$.
The triangle inequality gives \eqref{d:vtag:16}.
For \eqref{d:vtag:17}, add and subtract
$\nu_{j,t}e^{\Delta_jQ_{j,s}}\varphi$ and apply the total variation bound on the initial distributions and \eqref{d:vtag:7}.
The outer minimum uses the fact that both quantities being
compared are probabilities. For outcome-dependent recording, denote the two joint probabilities by $A_i,B_i$, with $c_i=A_i+B_i$ and $p_i=A_i/c_i$. Then
\[
 c_s(p_s-p_t)=(1-p_t)(A_s-A_t)-p_t(B_s-B_t).
\]
Its absolute value is at most $d$. Interchanging $s,t$ gives the other bound, proving the conditional version. Because the event was uniform
over every deterministic start and count, data-dependent
selection of one of them preserves coverage.
\end{proof}

Equation~\eqref{d:vtag:16} shows the trade-off between the number of observations and their relevance to the current law. New paid assays,
whether scheduled or triggered by evidence, permit shorter
windows. If the physical law changes without affecting the
observations to date, the history through that time contains
no evidence of the change.

Sequential change detection is well established \citep{adaptPage}. We use a simple bounded-difference test over a finite window. Its value here depends on whether the controller can afford the measurements, survive until detection, discard obsolete estimates and still pay for an appropriate response.

\par\Needspace{5\baselineskip}\noindent\textit{Detecting a change.}\enspace A narrow interval for the mean of past trials need not cover the response to the next one. A small set of repeated tests lets the controller compare the current law with its stored baseline.

\begin{thm}[Detecting an unannounced change in reaction rates]\label{loc:learning-main-1939}\label{d:rV23}
Fix a finite surveillance horizon with at most
$T_s$ completed sentinel checks and a finite set of sentinel cells $j=1,\ldots,J$. A sentinel is a protected aliquot paid for from the work reserve. Its binary mark has
conditional mean $\mu_{j,t}$. Its registered
preparation returns each aliquot to the same
assay state, so the conditional mark mean is
constant within each stationary law. Otherwise
the corresponding physical state-transfer bound
must be added to the thresholds below. A fixed round-robin
schedule attempts every cell once per sweep while the
incumbent retains its continuation route.

Parallel exposures require finite funded capacity. Reveal the
marks in order of exposure start within each cell, breaking ties
in a fixed order, and in the registered
round-robin order across cells. At each step the stated conditional mean among scored observations must hold given the preceding history, including all marks already revealed in that batch. Marginal means alone cannot distinguish repeated measurements from copies of a single bit. Conditional
independence as in Theorem~\ref{d:rV28} suffices.
A mark counts as post-change in the proof only if the entire
exposure of its aliquot follows the switch. The controller does
not receive this label.
Choose error allowances $\eta_0$ for the baseline and $\eta_d$ for later checks. Under the initial stationary law, let $\widehat\mu_{j,0}$ be the mean of $n_0$ completed marks for cell $j$. Store the resulting baseline intervals
\begin{equation}\label{d:vtag:17a}
I_j=[\widehat\mu_{j,0}-r_0,
      \widehat\mu_{j,0}+r_0]\cap[0,1],
\qquad
r_0=\sqrt{\frac{\log(2J/\eta_0)}{2n_0}}.
\end{equation}
After each subsequent completed sentinel check for cell $j$, provided its finite ring buffer contains at least $n$ marks, compute the rolling mean $\bar Z_{j,n}$ and
trigger recalibration when, and only when, the distance from that mean to the stored interval exceeds the monitoring radius $b_n$, that is,
\begin{equation}\label{d:vtag:17b}
\operatorname{dist}(\bar Z_{j,n},I_j)>b_n,
\qquad
b_n=\sqrt{\frac{\log(2T_s/\eta_d)}{2n}}.
\end{equation}
Start the surveillance buffers empty after acquisition. A completed check includes the paid threshold comparison whenever its buffer is full. The ring buffers together use $Jn$ bits. The controller must also store bounded counts and intervals and pay for each evaluation.

If the initial law persists, the probability of a false trigger between completion of the baseline and the end of surveillance, measured from the state before acquisition, is at most
$\eta_0+\eta_d$. Suppose instead
that at an unannounced exogenous time $\tau$ one
stationary law replaces the first and persists until
the detector has had $n$ completed post-change
marks of some cell $j_*$, with
\begin{equation}\label{d:vtag:17c}
|\mu_{j_*}^{\rm new}-\mu_{j_*}^{\rm old}|
\ge\Delta_0>2r_0+2b_n.
\end{equation}
On the simultaneous concentration event, the
detector has triggered by that $n$th post-change
mark of $j_*$, without a regime label or a known
change time. Fix an exogenous shift time $\tau$. Consider a \emph{reference surveillance policy} that follows the same paid sentinel schedule but defers the response to a trigger. From the state before acquisition, let $S_{\rm det}(D;\tau)$ denote the exact probability that baseline acquisition finishes before $\tau$ and the individual survives to complete those $n$ post-change marks within the $T_s$-check limit and by time $\tau+D$, where $D$ is measured from the change. The actual and reference policies have
identical physical trajectories until the actual
policy first triggers. Then
\begin{equation}\label{d:vtag:17d}
\Prob\{\text{baseline completes and post-change trigger by }\tau+D\}
\ge [S_{\rm det}(D;\tau)-\eta_0-\eta_d]_+.
\end{equation}
We cannot infer a deterministic bound on the delay or a positive
$S_{\rm det}(D;\tau)$ from sample separation alone. The first-passage term accounts for fuel, latency and incumbent failure.
\end{thm}
\begin{proof}\label{loc:learning-main-2018}
For each cell, apply the stopped product of Theorem~\ref{d:rV22} to its first $n_0$ scored marks before the switch, with constant conditional mean under the old law. A union bound gives simultaneous baseline coverage on completion, in the sense that all attained baseline intervals satisfy
$\mu_j^{\rm old}\in I_j$ with probability at least
$1-\eta_0$. Index a possible window by the global check number
$i\le T_s$ of its first scored mark. Start a stream at that check
and then take the next $n-1$ scored marks of its cell. This uses
a predictable rule because the previous count, the scheduled
cell and, once started, the chosen cell are known before each reveal.
The stopped product in the proof of Theorem~\ref{d:rV22} gives
probability at most $2e^{-2nb_n^2}=\eta_d/T_s$ of attaining
$n$ marks with deviation exceeding $b_n$ from their average
conditional mean. Every completed rolling window occurs this
way. A union bound over $i$ gives an event of probability at
least $1-\eta_d$ on which all windows satisfy the bound,
even if they overlap.
If the law remains unchanged, that mean lies in
$I_j$, so \eqref{d:vtag:17b} cannot fire on the joint event.

After the change, the window ending at the $n$th completed post-change observation of $j_*$ contains
only post-change marks. The interval $I_{j_*}$ has
width at most $2r_0$ and, on the baseline coverage
event, contains $\mu_{j_*}^{\rm old}$. Hence
$\operatorname{dist}(\mu_{j_*}^{\rm new},I_{j_*})
\ge\Delta_0-2r_0$. The window concentration event
then gives
$\operatorname{dist}(\bar Z_{j_*,n},I_{j_*})
\ge\Delta_0-2r_0-b_n>b_n$.
Thus the rule has triggered no later than that
check along the reference trajectory. Couple the
actual and reference policies with the same reaction
clocks and marks until the actual policy triggers.
On the joint concentration event there is no
pre-change false trigger, and the reference
completion event forces an actual post-change
trigger by $\tau+D$. Intersect these events and use
the union bound to get \eqref{d:vtag:17d}, without multiplying
events that need not be independent. The controller stores a finite ring buffer and a clock, senses the marks and compares intervals. The time and work spent on these operations enter
$S_{\rm det}(D;\tau)$.
\end{proof}

\par\Needspace{5\baselineskip}\noindent\textit{Choosing an action after a signal.}\enspace The signal tells the controller that its baseline may be obsolete. It says little about which action to take. That decision requires new estimates of the outcomes of each affordable action.

\begin{thm}[Recalibration and recovery after an alarm]\label{loc:learning-main-2063}\label{d:rV24}
Use the preceding detector in a declared environment
family that permits at most one law switch before the
proposed action horizon, or supplies a certified dwell
covering that horizon after the switch. The post-change
law remains stationary through a new calibration block
and the proposed action horizon. When the detector triggers, VCM immediately invalidates all existing action-value and model intervals and pays to erase the obsolete counts. It leaves AFM's protected
records in place until their separately tested
release rule \eqref{d:vtag:26a}--\eqref{d:vtag:26c} permits a change.
Let $\mathcal B$ be a predeclared finite set of
$B$ affordable action bundles, including no-op $0$.

For each bundle $b$, the incumbent now obtains
$n_c$ completed protected continuation marks
$Y_{b,\ell}\in\{0,1\}$ under the new law from the
registered post-debit assay construction. Write
$p_{b,\ell}=\Expect[Y_{b,\ell}\mid\mathcal F_{b,\ell-1}]$
for the predictable mark mean and
$\bar p_b=n_c^{-1}\sum_{\ell=1}^{n_c}p_{b,\ell}$.
Let $\beta_b\ge0$ be a uniform certified bound,
over every funded calibration path, on
$|\bar p_b-S_b(x)|$, where $x$ is the resulting
full post-calibration, post-evaluation state and
$S_b(x)$ includes the proposed bundle's further
work debit and latency. If this transfer bound is
unavailable, the direct mark interval cannot be
used for that bundle.
Let $\bar Y_b$ be the sample mean of the $n_c$ marks for bundle $b$. For error allowance $0<\eta_c<1$, put
\begin{equation}\label{d:vtag:17e}
c_{n_c}=\sqrt{\frac{\log(2B/\eta_c)}{2n_c}},
\qquad
I_b^{\rm new}=
[\bar Y_b-c_{n_c}-\beta_b,
 \bar Y_b+c_{n_c}+\beta_b]\cap[0,1].
\end{equation}
With probability at least $1-\eta_c$ over
pre-sampled potential marked outcomes, the
designated completed new-law block has
$S_b\in I_b^{\rm new}$
simultaneously. Define $\mathcal G_{\rm gap}$ as
the set of full funded post-calibration states
at which some registered bundle $b_*(x)$ has
the true post-change gap
\begin{equation}\label{d:vtag:17f}
S_{b_*}-S_0>
4c_{n_c}+2(\beta_{b_*}+\beta_0),
\end{equation}
and its registered vital-margin lower bounds and
any AFM certificates pass with strict slack.
At every state in $\mathcal G_{\rm gap}$ on the
simultaneous interval-coverage event, the same
proposed VCM gate \eqref{d:vtag:32f}, using only
the new intervals, selects a nontrivial bundle with a higher probability of surviving throughout the interval than doing nothing from the same funded state after calibration.

Let $S_{\rm rec}(D;\tau)$ be the exact full-process
first-passage probability, from before baseline
acquisition, of completing the baseline before the switch, triggering the detector, erasing the old counts, running all $Bn_c$ new protected trials, writing their results to memory and reaching
$\mathcal G_{\rm gap}$ for gate evaluation while
alive and funded by time $\tau+D$, where $\tau$ is
the time of the hidden shift. If $\eta_F$ is the predeclared simultaneous
failure budget for the separate vital-margin and
AFM certificates, then the probability of reaching
a correctly certified nontrivial action by $\tau+D$ is
at least
\begin{equation}\label{d:vtag:17g}
[S_{\rm rec}(D;\tau)
-\eta_0-\eta_d-\eta_c-\eta_F]_+.
\end{equation}
This is a post-detection guarantee. Before an
unknown change is observed, the VCM gate must use
the reachable hybrid-law enclosure described after
\eqref{d:vtag:32c}. Even a narrow interval cannot certify safety once the model is obsolete.
\end{thm}
\begin{proof}\label{loc:learning-main-2143}
Under the new stationary law, the protected marks
for each fixed bundle have predictable conditional
means. The effect of physical state variation during calibration is included in the declared $\beta_b$ relative to
the final post-debit state. Conditional Hoeffding's
inequality for their martingale differences gives
$\Prob(|\bar Y_b-\bar p_b|>c_{n_c})
\le\eta_c/B$. Taking the union over the $B$
predeclared bundles and adding the pathwise certified
transfer allowance proves simultaneous
coverage by \eqref{d:vtag:17e} for potential sequences, hence
also for physically completed blocks. On this
event the lower endpoint for $b_*$ is at least
$S_{b_*}-2(c_{n_c}+\beta_{b_*})$, while the
upper endpoint for no-op is at most
$S_0+2(c_{n_c}+\beta_0)$. Inequality \eqref{d:vtag:17f} makes
the former strictly larger.

The separately certified
margin floors and AFM checks make $b_*$ eligible.
The gate therefore selects at least one eligible
nontrivial bundle $b$. On coverage, $S_b\ge\inf I_b^{\rm new}>\sup I_0^{\rm new}\ge S_0$ by \eqref{d:vtag:32f}.
The probability of a statistical error in the baseline, detector, new action intervals, margin checks or AFM checks is at most $\eta_0+\eta_d+\eta_c+\eta_F$ by a union
bound. Intersect the event of no such failure with the exact first-passage completion event to obtain \eqref{d:vtag:17g}.
The calculation requires no assumed probability of successful acquisition or of post-change survival.
\end{proof}

\par\Needspace{5\baselineskip}\noindent\textit{When the measurements repay their cost.}\enspace Consider a device that can install a protective shield. The shield reduces later damage but exposes the device to a risk during installation. A change in the damage rate can therefore reverse the preferred decision.

\begin{prop}[A strict advantage after allowing for the cost of detecting a hidden rate change]\label{loc:learning-main-2178}\label{d:rV25}
There is an instance of VCM with finite positive rates and finite work in which the reaction law can change without warning. The calibrated incumbent receives no label announcing the switch. By paying for sentinel observations and recalibrating after a trigger, it achieves a strictly higher continuation probability than any policy choosing between the same two actions without those new protected observations. All policies start from the same distribution of live, funded states with a baseline in place. The comparison uses a common absolute deadline and includes the time and work spent on surveillance and recalibration.
\end{prop}
\begin{proof}\label{loc:learning-main-2191}
Use a one-hit lethal damage channel with hidden rate
$\lambda\in\{\lambda_L,\lambda_H\}$,
$0<\lambda_L<\lambda_H$. A shield reduces its rate
to $\rho\lambda$, $0<\rho<1$, after actuation latency
$0<\tau_a<H$, but installation exposes the focal
individual to an independent lethal Poisson clock
of integrated hazard $\gamma>0$. Work spent on the
shield and tests comes from the same store. Choose a finite
reserve strictly above their total debit so that
the remaining work does not itself change either
damage rate over this horizon. From the same
post-evaluation state, write $S_0$ for survival without the shield and $S_1$ for survival with it. Then
\begin{equation}\label{d:vtag:17h}
S_0(\lambda)=e^{-\lambda H},\qquad
S_1(\lambda)=
e^{-\gamma-\lambda\tau_a-\rho\lambda(H-\tau_a)}.
\end{equation}
Choose
\begin{equation}\label{d:vtag:17i}
(1-\rho)\lambda_L(H-\tau_a)
<\gamma<
(1-\rho)\lambda_H(H-\tau_a).
\end{equation}
The strict inequalities imply
$S_0(\lambda_L)>S_1(\lambda_L)$ and
$S_1(\lambda_H)>S_0(\lambda_H)$.
For example, the choice
\[(\lambda_L,\lambda_H,H,\tau_a,\rho,\gamma)
=(1/100,1/5,2,1/10,1/10,1/5)\]
satisfies
\eqref{d:vtag:17i} and gives $S_1(\lambda_H)>1/2$.
Here $D=1$ and both the damage and constructor margins equal one on surviving paths. Choose a work cap more than ten times the maximum total debit, including the cost of the longest abort, so every surviving work margin
exceeds $.85$. At every live decision, even after an interrupted observation, the probability of surviving the remaining interval without acting is at least $e^{-.4}$.
With the full installation hazard the conservative
bound for any remaining shield exposure is
$e^{-.4-.2}>.548$. When too little time remains, the guard requires the controller to do nothing. Thus even the smaller
bound gives $1.85e^{-.6}-1>0$ for every conditional
mean, uniformly over posteriors, fallback times
and live timeout cells. Use the same physical
boxes, with small outward slack, in \eqref{d:vtag:32t}.
We test for strict improvement separately.

After both policies have paid to establish the low-rate baseline, suppose a
physical environmental mechanism makes at most one
unannounced switch to $\lambda_H$ before the
surveillance block, with prior probability
$\pi\in(0,1)$, and cannot switch again before
the action horizon ends. The protected coupon
clocks are independent of the focal damage clock
conditional on the physical law. Before action,
the only other observable focal history is survival
with no damage. A protected sentinel coupon exposed for $t_s>0$
returns a damage mark with physical mean
$\mu(\lambda)=1-e^{-\lambda t_s}$, so
$\Delta_0=\mu(\lambda_H)-\mu(\lambda_L)>0$.
There are finite $n_0,n,T_s$ for which
$\Delta_0>2r_0+2b_n$ because both radii tend
to zero as $n_0$ and $n$ grow with $T_s$ proportional to $n$.

After a genuine trigger, a fresh paid block of
short-exposure damage coupons estimates the new
$\mu(\lambda)$. Its bounded-mark interval maps
through the strictly increasing inverse
$\lambda=-\log(1-\mu)/t_s$ to a rate interval.
For $n_r$ completed marks let
$r_r=\sqrt{\log(2/\eta_r)/(2n_r)}$, and invert
$[\widehat\mu-r_r,\widehat\mu+r_r]\cap[0,1]$
to obtain $[\ell_r,u_r]$. An upper endpoint of one gives no finite upper bound on the rate and requires
either a declared finite physical upper bound
or abstention. Hoeffding coverage is at least
$1-\eta_r$. The exact robust gate condition is
\begin{equation}\label{d:vtag:17ip}
\ell_r H-u_r[\tau_a+\rho_U(H-\tau_a)]>\gamma_U,
\end{equation}
because it is equivalent to the lower survival
bound for the shield exceeding the upper bound
for no-op when the previously paid invariant
shield calibration gives upper endpoints
$\rho_U\ge\rho$ and $\gamma_U\ge\gamma$.
As $n_r\to\infty$ in the stationary
high-rate block, $[\ell_r,u_r]$ contracts to
$\lambda_H$ on the coverage event. The strict
right inequality of \eqref{d:vtag:17i}, together with
sufficiently tight prior shield calibration,
therefore makes \eqref{d:vtag:17ip} pass for a sufficiently
large finite $n_r$. The registered positive vital margins
likewise pass after sufficiently narrow paid
bounds. At a later decision, replace $H$ in \eqref{d:vtag:17ip} by the time remaining before the fixed deadline.
The strict inequality persists when the paid
latency $\delta$ is sufficiently small.

The shield factor $\rho$ and installation hazard $\gamma$ are invariant
in this family. Paid reference tests bound them with strict slack.
For example, the first four tests in the proof of
Proposition~\ref{d:rV50} suffice. They do not reveal the current mode.
Charge the probability of a failed reference enclosure to $\eta_s$.
These short exposures supply VCM with intervals for the generator rates, avoiding the wait for the full-horizon observations in \eqref{d:vtag:17e}.
If there is no switch and the detector does not trigger, the controller takes no action. The reachable-law
enclosure may prevent a pre-trigger shield
certificate, but cannot create a false one.

Let $A=S_0(\lambda_L)-S_1(\lambda_L)>0$ and
$B=S_1(\lambda_H)-S_0(\lambda_H)>0$.
An observation-free policy, including randomised
choices with the same prior and action library, has
value no larger than
\[
V_{\rm fixed}=\max_{a\in\{0,1\}}
\{(1-\pi)S_a(\lambda_L)+\pi S_a(\lambda_H)\}.
\]
Indeed, while the focal individual survives it
receives no nonlethal rate observation. For each $\lambda$, the probability of survival after delayed installation cannot exceed that under immediate installation, since delaying activation by $t$ multiplies
its success by $e^{-(1-\rho)\lambda t}\le1$.
Randomised waiting and conditioning on still being
alive are mixtures of such pre-sampled waiting
times and no-op, so cannot exceed $V_{\rm fixed}$.
If the branch is known, the value is
$V_{\rm inf}=(1-\pi)S_0(\lambda_L)
+\pi S_1(\lambda_H)$, and direct subtraction gives
\begin{equation}\label{d:vtag:17j}
V_{\rm inf}-V_{\rm fixed}
=\min\{(1-\pi)A,\pi B\}>0.
\end{equation}
Choose $\varepsilon,\delta>0$, with
$\delta<H-\tau_a$, and positive error budgets
$\eta_0,\eta_d,\eta_r,\eta_s$ such that
$\eta_0+\eta_d+\eta_r+\eta_s+\varepsilon
+2\lambda_H\delta$ is smaller than \eqref{d:vtag:17j}.
Choose $0<t_s<\delta/3$, then finite baseline,
detector, and new-rate sample counts for those
error budgets. Baseline acquisition precedes the shared
comparison state. Use fixed padding and a common maximum
debit regardless of the coupon outcomes. Then, conditional
on the law, survival over this fixed baseline schedule
depends only on the independent focal clock. Conditioning
on that survival preserves the coupon bounds. If outcome-dependent delays are admitted instead, intersect coverage
with completion before calculating a conditional error.
With sufficiently fast but finite construction and readout rates for the protected aliquots, finite parallel test capacity and a finite work reserve, we can bound the probability of failing to process the paid short exposures in their assigned slots within $\delta$ of baseline acquisition by $\varepsilon$ on the potential schedule,
while leaving the
target's work above its guard. Here $\eta_r$ is
the new-rate interval's failure budget.

The detector and gate use only those marks and the invariant shield calibration paid for earlier. The branch remains hidden. If the gate compares posterior continuation
values, the live-word test in Proposition~\ref{d:rV50} passes
on the same typical high-rate words for sufficiently large
finite samples.
Deferring shield activation by at most $\delta$
reduces its absolute-horizon survival by no more
than $\lambda_H\delta$, since
$1-e^{-(1-\rho)\lambda_H\delta}
\le\lambda_H\delta$. This calculation already includes the target's exposure while
the observations finish. Allowing $2\lambda_H\delta$ in total
therefore gives the conservative bound
\begin{equation}\label{d:vtag:17k}
V_{\rm test}\ge V_{\rm inf}
-\eta_0-\eta_d-\eta_r-\eta_s-\varepsilon
-2\lambda_H\delta.
\end{equation}
With the chosen finite counts, throughput and reserve, the total deduction in \eqref{d:vtag:17k} is smaller than the strict gap \eqref{d:vtag:17j}. This gives
$V_{\rm test}>V_{\rm fixed}$. All rates, counts,
capacities, and costs stay finite and positive.
From a pre-baseline state, let both compared policies
run the same paid baseline acquisition and use the
same fallback on failure. Its finite funded completion
probability is positive. Independence of the later
switch from that baseline and the uniform reserve
slack preserve the strict conditional gap after
integration over completed baseline states. The unconditional comparison therefore remains strict after both policies pay for the shared baseline.
This example establishes an advantage within the specified family. Other changes may be undetectable or too costly to test.
\end{proof}

\begin{prop}[Observation limit for hidden changes]\label{loc:learning-main-2392}\label{d:rV26}
Suppose two possible post-switch physical laws
give identical distributions of every affordable
predecision observation history, including survival
and the controller's internal randomness, for every
admissible sensing policy. Suppose one of two
irreversible actions succeeds only under the first
law and the other succeeds only under the second,
with equal prior probabilities and a common predecision survival probability $s$. Then no
policy can have unconditional success probability
above $s/2$ by that decision deadline.
\end{prop}
\begin{proof}\label{loc:learning-main-2405}
If $s=0$ there is no success. Otherwise condition on reaching the decision. The law of the
complete observed history is the same under both
physical laws, so any measurable randomised policy
chooses the first action with the same probability
$q$ in each. Its mean conditional success is
at most $(q+(1-q))/2=1/2$. Multiply by the common
predecision survival probability $s$. Thus a
general claim of adaptive response to arbitrary
unannounced changes requires either an informative
paid observation or an action that works under both
laws. Changing the update rule cannot supply the
missing information.
\end{proof}

\par\Needspace{5\baselineskip}\noindent\textit{Repeated changes.}\enspace When the environment can switch during observation, we track the joint distribution of the hidden regime and the surviving physical states. A report can change the probabilities assigned to either or both.

\begin{thm}[Filtering when the hidden regime changes repeatedly]\label{loc:learning-main-2422}\label{d:rV27}
Let $\mathcal K$ be a finite safe physical state set
and $\mathcal E$ a finite hidden environment set.
During action $u$, the physical state in mode $e$
has killed subgenerator $Q_{u,e}^{\mathcal K}$.
The hidden mode has generator $A$, and a jump
$e\to e'$ applies a specified substochastic
physical transition kernel $M_{ee'}$ on the same
declared material lineage. The process is killed on leaving that lineage. On
$\mathcal K\times\mathcal E$ define
\begin{equation}\label{d:vtag:17l}
\mathbb Q_u((x,e),(x',e'))=
\begin{cases}
Q_{u,e}^{\mathcal K}(x,x')
+A_{ee}\mathbf1_{\{x=x'\}},&e'=e,\\
A_{ee'}M_{ee'}(x,x'),&e'\ne e.
\end{cases}
\end{equation}
All switching, sensing, computation, and action
work debits are included in $x$ and its admitted
transitions. From a funded post-debit conditional
distribution $\nu$ on the joint safe states,
the exact probability that the same individual survives throughout the interval is
\begin{equation}\label{d:vtag:17m}
S_u(H)=\nu e^{H\mathbb Q_u}\mathbf1.
\end{equation}
This semigroup includes any finite number of
unannounced mode switches during $H$.

For a paid assay of duration $\Delta$ whose action
is fixed until its readout, let
$K_y$ be its nonnegative marked substochastic
kernel on the joint safe states. Each row gives
the probability of ending alive in each state
with observed mark $y$, including all sensed
endpoint coordinates. Include a no-mark outcome
so that $\sum_y K_y=e^{\Delta\mathbb Q_{\rm assay}}$.
If the current joint distribution is $\nu$ and
$\nu K_y\mathbf1>0$, then after observing $y$
and survival the exact physical conditional law is
\begin{equation}\label{d:vtag:17n}
\nu^+_y=\frac{\nu K_y}{\nu K_y\mathbf1},
\qquad
\Prob(y,\text{alive}\mid\nu)=\nu K_y\mathbf1.
\end{equation}
For a set $\mathcal P_t$ of admitted pairs
$(\nu,\vartheta)$, where $\vartheta$ specifies
$A,Q,M,K_y$ within predeclared physical ranges,
the proposed VCM rule updates its joint posterior and rate
set by applying \eqref{d:vtag:17n} to every pair with positive
denominator, enclosing the result outward in its
finite paid memory. The update uses no knowledge of the hidden mode. If an enclosure or a justified
positive likelihood denominator is unavailable,
it uses all physically allowed distributions and rates. The lower and upper survival bounds over the resulting set are
\begin{equation}\label{d:vtag:17o}
\underline S_b=\inf_{(\nu,\vartheta)\in\mathcal P_t}
\nu e^{H\mathbb Q_b(\vartheta)}\mathbf1,
\qquad
\overline S_b=\sup_{(\nu,\vartheta)\in\mathcal P_t}
\nu e^{H\mathbb Q_b(\vartheta)}\mathbf1.
\end{equation}
The finite grid with outward rounding and the Poisson tail bound in \eqref{d:vtag:32g}, together with a bound on the entire joint generator, give valid intervals.
If the true initial pair is in $\mathcal P_0$ and
each paid confidence-set update contains its true
parameter with simultaneous probability at least
$1-\eta$, then on that event the set of posteriors after each completed update contains the true conditional law.
Consequently, on the same event, at every completed decision in the
declared finite horizon, \eqref{d:vtag:32f} certifies the actual advantage
in pathwise survival over doing nothing after the evaluation debits.
The advantage is nonnegative, strictly positive exactly when the rule
chooses a nontrivial action, even with repeated hidden switches. The
proof does not require identification of $A$ from an uninformative assay.
\end{thm}
\begin{proof}\label{loc:learning-main-2500}
In each row of \eqref{d:vtag:17l}, the entries with $e'=e$ sum to
$A_{ee}$ minus the within-mode killing rate. The other
entries contribute at most $\sum_{e'\ne e}A_{ee'}$.
Thus $\mathbb Q_u$ is a killed generator.
The finite-state forward equation gives \eqref{d:vtag:17m},
including every switch count in its exponential
series. The marked kernels partition its alive
paths by the physically observed outcome. Bayes'
rule on that partition gives \eqref{d:vtag:17n}, including
selection caused by focal survival. Induction over
paid observations shows that if the true pair was
in the pre-observation set, its positive-likelihood
posterior is in the exact set image. Outward
rounding cannot remove it. Conditional confidence
sets may fail, but the declared simultaneous
coverage event excludes that failure at every
registered update.

On that event the true value
of \eqref{d:vtag:17m} lies in \eqref{d:vtag:17o}. The finite-state
uniformisation and Duhamel bounds after \eqref{d:vtag:32g}
apply to $\mathbb Q_b$ just as to $Q_b$,
with every multiplication and interval operation
charged. For the selected action $b$ let $g_b=\underline S_b-\overline S_0$ when $b\ne0$, and $g_0=0$. When a nontrivial action passes the gate, $S_b-S_0\ge g_b>0$ by \eqref{d:vtag:32f}. Otherwise the rule chooses $b=0$, so $S_b-S_0=g_0=0$
identically. These two cases exhaust completed decisions, including abstentions. Strict gain on every decision
is impossible even with exact information. If all actions have the same killed generator and costs, every action
ties the baseline. The comparison begins after evaluation, so it cannot offset losses already incurred by then.
\end{proof}

\begin{thm}[Tracking repeated changes at a cost]\label{loc:learning-main-2531}\label{d:rV28}
In the two-mode instance of \eqref{d:vtag:17l}, suppose the
mode-jump exit rate is at most $a$ in either mode.
Previously paid protected calibration supplies
mark-mean intervals $I_L,I_H$ with unconditional
simultaneous failure budget $\eta_{\rm cal}$.
All protected aliquots are prepared in the same registered assay state. Given the history and mode at the start of each block, its potential marks with that mode held fixed are independent Bernoulli draws with the corresponding mean. The actual experiment uses the same clocks until the first switch. Completion or survival may depend on the marks.
Fix a predeclared $\Delta_{\min}>0$. The rule
accepts those intervals for tracking only when
$\inf I_H-\sup I_L\ge\Delta_{\min}$,
and otherwise abstains.
At a predictable sensing epoch, the incumbent
constructs and exposes $n$ independent protected
sentinel aliquots in a funded block lasting at most $W_s$, reads their marks, and chooses mode
$H$ exactly when the empirical mean exceeds
$h_*=(\sup I_L+\inf I_H)/2$.

The calculation accounts for the physical costs of exposure, readout, storage and comparison, as well as survival of the target throughout the block. With
positive declared preparation, readout, and
comparison debits $c_p,c_r,c_h$, a completed block
debits at least $n(c_p+c_r)+c_h$ work and stores
a count in $\lceil\log_2(n+1)\rceil$ bits plus
the two calibrated intervals. Every launch checks
the current reserve and capacity guard.
The probability of accepting calibration,
completing the block alive, and misclassifying
the readout mode, measured from before the
calibration attempt, is bounded by
\begin{equation}\label{d:vtag:17p}
\Prob\{\text{accepted, complete alive, misclassify}\}
\le \eta_{\rm cal}+aW_s
+e^{-n\Delta_{\min}^2/2}.
\end{equation}
Equivalently, if $S_{\rm block}$ is the exact
full-process probability that calibration is
accepted and the block completes alive and funded
by its deadline, then
\begin{equation}\label{d:vtag:17q}
\Prob\{\text{accepted, complete alive, classify correctly}\}
\ge [S_{\rm block}-\eta_{\rm cal}
-aW_s-e^{-n\Delta_{\min}^2/2}]_+.
\end{equation}
Consider at most $K$ predictably scheduled blocks in a finite horizon. Let $S_{1:K}$ be the probability that the policy accepts the common calibration and completes all blocks, paying their actual costs. The probability that the individual survives all $K$ blocks and identifies the correct mode at each readout is at least
\begin{equation}\label{d:vtag:17r}
\left[S_{1:K}-\eta_{\rm cal}
-\sum_{k=1}^K
\left(aW_{s,k}+e^{-n_k\Delta_{\min}^2/2}\right)
\right]_+.
\end{equation}
Between readouts, use the full filter \eqref{d:vtag:17n} and joint generator \eqref{d:vtag:17l} to evaluate survival under a proposed action. The last observed mode may already have changed. The bounds do not guarantee tracking when the environment switches faster than the system can complete its paid measurements.
For a fixed feasible block latency $W_s$ and
target classification-error budget
$aW_s+\eta_{\rm cal}<\epsilon<1$, the explicit
sufficient count is
$n>(2/\Delta_{\min}^2)
\log[1/(\epsilon-aW_s-\eta_{\rm cal})]$,
subject to the displayed work, slot, and
first-passage completion guards.
\end{thm}
\begin{proof}\label{loc:learning-main-2608}
At the start of each block, couple the observed marks to a potential
experiment with the entry mode frozen. Use the same clocks
until the first switch. When the calibration intervals cover the true means, the conditional means
in the frozen experiment belong to $I_L$ or $I_H$ and are at
least $\Delta_{\min}/2$ from the threshold in the appropriate
direction. A wrong completed decision without a switch
implies a wrong decision on the potential sequence.
Hoeffding's one-sided inequality at the assigned count bounds this probability by
$e^{-2n(\Delta_{\min}/2)^2}
=e^{-n\Delta_{\min}^2/2}$.
The bounded mode-exit rate gives
$\Prob\{\text{a switch during the block}\}
\le1-e^{-aW_s}\le aW_s$ even when the block
starts at a predictable random time. A union bound that includes calibration failure proves \eqref{d:vtag:17p}. Intersecting the complement of the combined error event with the exact paid completion event gives \eqref{d:vtag:17q}, without treating survival
and correct sensing as independent. For $K$
blocks, use the same calibration event once,
then a union bound over each block's switch
and sample error. The physical completion event
already includes all $K$ work debits and target
hazards, proving \eqref{d:vtag:17r}.
\end{proof}

\begin{prop}[Strict benefit under a law permitting repeated switches]\label{loc:learning-main-2634}\label{d:rV29}
The strict paid advantage in \eqref{d:vtag:17j}--\eqref{d:vtag:17k} persists
in an open family with positive finite hidden-mode
switch rates, where more than one switch during the
action horizon has positive probability. The advantage is unconditional under that law. The controller can still fail to respond to individual switches.
\end{prop}
\begin{proof}\label{loc:learning-main-2642}
Extend the two-mode example by adding independent physical clocks for mode changes, with strictly positive exit rates in both modes bounded above by $a>0$, and include
these clocks in \eqref{d:vtag:17l}. Give the controller only a
predeclared, physically justified rate box
$0\le A_{ee'}\le a_{\max}$, with $a_{\max}$
sufficiently small. It receives no actual switch
times or mode labels.
Starting from the common state after baseline acquisition, couple this process to the example without switches until the first mode jump. For any fixed paid policy and absolute
comparison horizon $T$, their success probabilities
differ by at most
$1-e^{-aT}\le aT$. This bound is uniform over
policies, since the coupling uses the same clocks
and marks before that first jump.

Let
$g=V_{\rm test}(0)-V_{\rm fixed}(0)>0$ from
\eqref{d:vtag:17k}. The same finite decision tree based on paid observations has value at least $V_{\rm test}(0)-aT$,
whereas the best policy without those observations
has value at most $V_{\rm fixed}(0)+aT$.
Choose $0<a\le a_{\max}<g/(2T)$. The net advantage remains
strict. This comparison already holds for the original tree, independently of whether a posterior comparison makes identical choices. To implement the latter version, fix the paid tests and common deadlines first. With both switching rates set to zero, choose the better affordable terminal continuation for each observed string and take the default at a tie. Conditioning on that string shows that the resulting expected value is at least the value of the original choices on the same schedule. Choose the latency and risk of the extra computation small enough to preserve a strictly positive gap.

There are only finitely many strings. For each string of positive likelihood, the posterior continuation values under \eqref{d:vtag:17l}--\eqref{d:vtag:17o} are continuous at zero by continuity of the finite matrix exponential and a nonzero denominator. Choose outward intervals fine enough to certify the strict comparisons. Any remaining ties at zero incur arbitrarily small loss in a sufficiently small rate box. The coupling also bounds the total mass of new strings by $aT$. Thus both the interval errors and the extra paid costs can fit inside the remaining gap after reducing $a_{\max}$ if needed. Since both exit rates are positive, two or more switches before $T$ have positive probability. The generator retains their work and survival effects without reporting the switches.
\end{proof}

\par\Needspace{5\baselineskip}\noindent\textit{Replacing a material trial by a prediction.}\enspace Prediction can save the time and work of another trial. The comparison must start before inference, since both the prediction and the physical test consume resources the system may later need.

\begin{prop}[A sharp error bound for virtual trials]\label{loc:learning-main-2674}\label{d:rV30}
At a fixed ready state, let $V_i^M$ be the exact conditional probability of a successful handoff given survival through paid inference and upkeep, for the choice of candidate $i$, and let $\widehat V_i^M$ be the
internal prediction built from \eqref{d:vtag:16}, kinetic transfer \eqref{d:vtag:5},
and the first-passage renewal kernel \eqref{d:vtag:8}. Suppose the
resulting simultaneous, paid calibration interval has
$|\widehat V_i^M-V_i^M|\le\varepsilon$ for every available
$i$. Let $s_M$ be the separately calculated probability of
surviving the model's inference latency, and let $P_T$ be
the exact full success probability of the physical-trial
policy from the same starting state and available resources,
including its assay cost and latency. If the model selects
$\widehat i\in\arg\max_i\widehat V_i^M$, then
\begin{equation}\label{d:vtag:18}
P_M\ge s_M\bigl(\max_i V_i^M-2\varepsilon\bigr).
\end{equation}
The model thus has a certified advantage over a fresh material trial whenever the right side of \eqref{d:vtag:18}
exceeds $P_T$. The statement applies only once the individual has paid for and survived acquisition and calibration. If those paths have success kernels $K_A$ and
$K_{T,A}$ for model and trial comparators, respectively,
the fair comparison from before acquisition uses
$K_AK_M^n$ versus $K_{T,A}K_T^n$, with all work and
environmental state retained in the matrix products.
\end{prop}
\begin{proof}\label{loc:learning-main-2701}
Let $i^*$ maximise $V_i^M$. Uniform calibration gives
$V_{\widehat i}^M\ge\widehat V_{\widehat i}^M-\varepsilon
\ge\widehat V_{i^*}^M-\varepsilon
\ge V_{i^*}^M-2\varepsilon$.
For $0\le\varepsilon\le1/2$ take $v=1/2$. The loss $2\varepsilon$ is attained when two true values
$v-\varepsilon$ and $v+\varepsilon$ are both predicted as
$v$ and the tie favours the first. For a choice fixed by the stored prediction, multiply the conditional success by $s_M$. If the choice also depends on a new inference receipt, apply the same inequality at each such receipt and integrate both sides against the full live receipt kernel. The conditional values then include the state distribution given that receipt. If $s_M=0$, both the success and its lower bound are zero. When $V_i^M$ already integrates inference failure, use $s_M=1$ to avoid charging it twice.
This proves the sufficient comparison. Conditioning on the
actual state after acquisition yields the indicated products,
including all training failures and work charges.
\end{proof}

\begin{thm}[Learning when a cue can replace a physical trial]\label{loc:learning-main-2718}\label{d:rV31}
Consider the physical two-regime race of \eqref{d:vtag:10}--\eqref{d:vtag:13},
but now let each regime emit one of two distinct
observable cues $z\in\{a,b\}$. The one-to-one
cue-to-regime mapping is initially unknown to
the individual. Neither cue is a task identifier or a
label of the successful candidate. For each
cue, the incumbent obtains $n$ funded,
protected stage-assay marks of candidate
type $1$, paying the full construction,
substrate, sensing, and memory-write costs.
The cue process has positive-rate paths to
both cues during acquisition, and the
controller's bounded counters and memory
can store the $2n$ outcomes and final bit.
Let $u_H>u_L$ be the resulting mark
probabilities and $\Delta_u=u_H-u_L$.
Assume the two physically derived action gaps
$\alpha_0v_H-\alpha_1v_L$ and
$\alpha_1v_H-\alpha_0v_L$ are positive.
Then type $0$ is preferable in regime $0$
and type $1$ in regime $1$ after all post-decision costs are paid.
The internal learner stores one bit indicating
which cue has the larger sample mean and
thereafter selects type $1$ on that cue and
type $0$ on the other.

For each cue the registered assay law stays fixed, with fresh race clocks and the same conditional productive probability on each potential trial. A failed write or interrupted trial terminates acquisition. Thus completed records are prefixes of those potential sequences. The joint probability of completing acquisition with a wrong map is at most
\begin{equation}\label{d:vtag:18a}
\delta_n=4\exp(-n\Delta_u^2/2).
\end{equation}
Let the one-bit readout and inference latency
be $\tau_m<\tau$, with every physical debit
$c_m$ paid. Let the material-only route on
each new challenge perform the current
one-probe trial of \eqref{d:vtag:12}, with debit $c_p$.
Both routes have the same constructed
candidate supply, initial work, cues, and
post-promotion reaction law. Conditional on
the correct learned map and adequate
remaining work, the two routes have the following success probabilities from the paid, preloaded state of Theorem~\ref{d:rV18}, with a fresh fair challenge independent of the acquisition history.
\begin{equation}\label{d:vtag:18b}
\begin{aligned}
P_m^{\rm good}
 &=e^{-h_T\tau_m}\frac{(\alpha_0+\alpha_1)v_H}{2},\\
P_p
 &=\frac{e^{-h_T\tau}}2
 \left[\alpha_0((1-u_L)v_H+(1-u_H)v_L)
 +\alpha_1(u_Lv_L+u_Hv_H)\right].
\end{aligned}
\end{equation}
There is a nonempty open set of finite
positive rates with $P_m^{\rm good}>P_p$.
Let $A$ be the event that the individual obtains all
$2n$ marks, completes every required finite-rate
load and quench, writes the learned bit, and remains
alive. Define $S_A=\Prob(A)$ from the full
acquisition generator, including cue waiting,
construction, work debits and hazard. For a fixed acquisition deadline $D_A$, compute
\[
S_A(D_A)=\Prob_{x_A}\{
\tau_{\rm learned}\le D_A,
\ \tau_{\rm learned}<\tau_\dagger\},
\]
where $\tau_{\rm learned}$ is first entry into a funded, ready state with the learned map in place from initial
state $x_A$. The full timed hybrid process, including
elapsed assay clocks, determines this hitting
probability. Hereafter $A$ requires acquisition by the deadline $D_A$. For a declared
finite sequence of $T$ regenerative challenges, suppose that each paid preparation reaches the common preloaded class with certainty, the cue law is unchanged and the challenge and race clocks are fresh given the history at each new start. Assume that after every successful duty and clean-up the retained state permits the next prescribed preparation, with the learned bit intact on the model route. Then the model route has the lower bound
\begin{equation}\label{d:vtag:18c}
\Prob(\text{acquire and survive }T)
\ge [S_A-\delta_n]_+
  (P_m^{\rm good})^T .
\end{equation}
The material-only route has probability
$P_p^T$ under the same challenge law.
More generally, suppose that before each challenge, including the first, the paid preparation has conditional success probability $q>0$ from every reached start on both routes, with the same subsequent laws on success. Then both the lower bound and the material probability acquire the factor $q^T$. For varying conditional probabilities retain the actual preparation and service kernels in chronological order as in Proposition~\ref{d:rV30}.
With a common positive factor the reliability comparison is unchanged. The model improves reliability and saves work on the completed schedule whenever the right side of
\eqref{d:vtag:18c} exceeds $P_p^T$ and
$C_A+Tc_m<Tc_p$, where $C_A$
is an upper bound on the full physically
charged acquisition and model-storage
work on $A$, including load, quench, and
record writes. Here $c_m$ and $c_p$ are the respective total work charges per completed challenge after subtracting identical costs, including any differences in actuation, disposal, restoration and subsequent storage. For fixed charges, add the same preparation, duty and clean-up costs on both sides when computing the required reserve. With varying charges, upper bounds on the model bill and lower bounds on the material bill give a sufficient test. This compares the work of completing the schedule. Expected expenditure through interruption uses the attempted-period costs of Proposition~\ref{d:G:prop:repeat}. An equally informed reactive circuit that stores the same cue map implements the same prediction. The comparison establishes no advantage over such a circuit.
\end{thm}
\begin{proof}\label{loc:learning-main-2820}
For either cue, Hoeffding's inequality on its potential sequence
bounds the probability that its sample
mean differs from its true mark
probability by at least $\Delta_u/2$
by $2e^{-n\Delta_u^2/2}$.
A union bound over the two cues gives
\eqref{d:vtag:18a}. On the complementary event
the sample ordering is correct.
Then the model selects the action with
the larger fully paid continuation value
in either regime. Independent loss before the decision through $\tau_m$ gives the first
expression in \eqref{d:vtag:18b}. The second is \eqref{d:vtag:12}
with the actual promotion and clean-up factors. At $h_T=0$, subtraction gives
\[
P_m^{\rm good}-P_p
=\tfrac12\left[
u_L(\alpha_0v_H-\alpha_1v_L)
+(1-u_H)(\alpha_1v_H-\alpha_0v_L)
\right]>0.
\]
Both gaps are positive by premise and
$0<u_L<u_H<1$ at finite positive rates.
For any $h_T\ge0$, discounting both values by
$e^{-h_T\tau}$ preserves this strict gap, and using the
shorter inference latency only improves the model value. The action-gap premises hold
on a nonempty open set, for instance by
taking $k_H$ large and $k_L$ small while
keeping both $\alpha_i$ positive.

Let $G$ be the event that the learned map
is correct in the potential assay sequence.
The acquisition protocol is strong Markov
after adjoining cue counts, pocket state,
bounded model record, and elapsed assay
clocks. Killing it at physical failure or
deadline and making the first learned-ready
state absorbing gives the displayed hitting
probability for $S_A(D_A)$. It includes every actual
load and quench. The bound uses the actual $S_A$, which can
vanish. A positive probability of reaching either cue separately
does not ensure a joint path to all $2n$ marks. The first arrival could leave the source permanently in one mode.

For an explicit joint path, let an exogenous source alternate the
two cues and hold each through its record. Include the copy of the reusable candidate in the first paid preparation and use an activation check in later preparations. Allow one unit of time each for cue arrival, paid preparation, substrate loading, quenching after a timeout and writing the record.
Each required operation runs at rate $r$ against holding loss $h$.
During an assay of length $\tau$ the same independent loss
clock runs. Write $f=F(r,h,1)$. At catalytic rate $k$, the probability of a successful record is
\[
 R_k=f^4e^{-h\tau}
 \left[F(k,b,\tau)+F(b,k,\tau)+e^{-(k+b)\tau}f\right].
\]
Only the timeout branch pays the quench factor. Use another
unit slot for the final comparison and write, and two for disposal
and trial closure, at the same rates. Reserve the work for all
slots and the next opening, with separate trial counters and
model storage. The prescribed path clears the pending trial
and reaches readiness within $2n(5+\tau)+3$ time units.
It contributes $f^3(R_{k_L}R_{k_H})^n>0$ to $S_A$.
For fixed $n$, this mass tends to one as $r\to\infty$
with $h=1/r$, since the three assay outcomes exhaust the race.

The uniform concentration result gives
$\Prob(G^c)\le\delta_n$, even though
the physical acquisition event $A$ can
depend on mark outcomes through its
quench times and survival. Therefore
$\Prob(A\cap G)\ge[S_A-\delta_n]_+$. A product of
completion and coverage probabilities would require a
separate independence or conditional bound.
From each reached start with a correct map, the conditional mass for preparation followed by service and clean-up is $qP_m^{\rm good}$. On the material route it is $qP_p$. Successive conditioning therefore gives the stated products, including \eqref{d:vtag:18c} for $q=1$. Conditioning on future survival would not justify this multiplication.

For example, after a promotion keep the new incumbent and stage the opposite type next time. Use symmetric rates and prices for the two orientations, reading $0,1$ in the race formulas as incumbent and spare respectively. The stored bit still predicts the preferred physical type. A paid comparison with the current incumbent determines whether to keep or switch. With independent fair regimes the relative match is fair at each start, so both success formulas persist. Copy and load the spare before each draw in two paid slots, each with productive rate $r$ against loss $h$ and cutoff one. With no other hazards in these slots this gives $q=F(r,h,1)^2>0$. Charge both slots to the common deadline. Equalise the total costs of the two clean-up routes by a fixed funded allowance spent on each, and include the read, comparison and probe costs in their respective bills. Choose a finite reserve covering acquisition and all $T$ preparations, duties, responses and clean-ups on either route. This supplies a regenerative instance without resetting the incumbent or its work store. The inequality on
work costs states when the model
uses less of that reserve. Choose $n$
so $\delta_n<1$, then choose finite
positive preparation rates, a sufficiently
long finite acquisition deadline, and sufficiently
small positive hazards to obtain
$S_A>\delta_n$. Since
$P_m^{\rm good}>P_p$, sufficiently
large finite $T$ then overcomes the
positive one-time survival and
work costs whenever $c_m<c_p$.
\end{proof}

After an unannounced change in the cue law, the
old bit is not guaranteed correct. A generic paid validation schedule can repeat the two-cue assay
at most $B$ challenge intervals after a change.
If each cue then supplies $n$ new protected marks
under a stable new law and the new separation
exceeds twice the applicable radius in \eqref{d:vtag:16},
the same concentration event makes the new
ordering correct after those $2n$ marks.
When validation starts within $B$ opportunities and every requested cue yields a usable mark at the next opportunity, the delay is at most $B+2n$ opportunities, conditional on funding and survival. If arrivals are uncontrolled or completion is delayed, retain marks from both streams as they arrive. Let $\tau_j(n)$ count opportunities from the start of validation to the $n$th usable observation of cue $j$, including intervening waits. The sampling phase then takes $\max_j\tau_j(n)$ opportunities, possibly infinitely many. Even a fair independent sequence can contain an arbitrarily long run of just one cue. At a fixed assay debit $c_p$ per retained mark, the $2n$ marks cost $2nc_p$ plus memory and inference debits. Otherwise sum the actual assay debits, including any required quenches. Charge any additional waiting and discarded observations separately. A change that leaves no observable mark difference cannot be identified from these cues.

\subsection{Which resource histories can be merged?}
\label{learn:resource}

A prediction based on present output can miss a loss of
capacity to respond to the next challenge. Viability theory
allows an enlarged state and state-dependent controls
\citep{citeAubin}. Existing formulations also address how constraints are maintained and varied and how constitutive processes are regulated
\citep{orgClosure,montevil2016,orgRegulation}.
A meaningful comparison therefore specifies the physical
state, shock law, costs and observations available on
each side.

\begin{prop}[Forecast error for indistinguishable histories]\label{loc:learning-main-2922}\label{learn:omission}
Suppose two histories yield one reading $h$ but their
probabilities of continuing through the next prescribed
challenges are $p_R,p_P$. The minimum worst-case absolute error of a common forecast is $|p_R-p_P|/2$.
\end{prop}
\begin{proof}\label{loc:learning-main-2928}
For any proposed $q(h)$ the two absolute errors sum to at
least $|p_R-p_P|$. The midpoint attains the bound on their
maximum. A forecast can therefore be calibrated for the pooled population and still be inaccurate on both histories.

Consider epochs of four ticks. Initially all stores are full. The work store holds 12 units, each of two ordinary stores holds six units and each of two revision stores holds five. Debit four from
each ordinary store per epoch. Every mismatch requires
four additional work units and one unit from each revision
store at entry. Each tick allocates two units to work,
one to each ordinary store and one to each revision
store in the renewable system. A seventh unit goes to waste. One of the two work units pays the running cost. In the other system
divert both revision allocations to waste. Export overflow
in both systems. Under constant matching conditions the
capped stocks, total inputs, total waste and ordinary
outputs agree at every boundary. Even under alternating
conditions, four ticks restore the work and ordinary
stores. The renewable revision stores refill to capacity, so induction gives indefinite operation under these alternating inputs.
In the second system, each revision store holds $5-j$ after $j$ required changes,
so the fifth is possible and the sixth is blocked.
The survival probabilities through six mandatory changes
are one and zero under these deterministic laws. The
conclusion applies when the reading omits the difference
in replenishment.
\end{proof}

\begin{prop}[A horizon set by the supply of a required component]\label{loc:learning-main-2958}
\label{learn:debt}
Start at stock $U_0\ge u_{\min}$ and require $U_j\ge u_{\min}$ at
each return. Suppose every admissible route completing
one challenge of duration $H$ spends at least $r>0$ of
the component and can restore at most $b(H)$ on that path.
For $b(H)<r$ the number of completed returns is at most
\[
 \left\lfloor\frac{U_0-u_{\min}}{r-b(H)}\right\rfloor.
\]
\end{prop}
\begin{proof}\label{loc:learning-main-2969}
Sum $U_{j+1}\le U_j-r+b(H)$ to obtain
$U_N\le U_0-N(r-b(H))$, then use the terminal guard.
If even before restoration the debit must leave
$u_{\min}$, a positive number of completions also requires
$U_0\ge u_{\min}+r$. Apply the same sum up to the last
entry to obtain the stronger cap
$1+\lfloor(U_0-u_{\min}-r)/(r-b(H))\rfloor$.
At $b(H)\ge r$ the first inequality still holds but gives
no assurance of restoration.
\end{proof}

To test this prediction prospectively, one can measure a
required debit, rule out bypasses and suppress restoration
while holding the initial stock, ordinary repair, input and
observations fixed. The resulting limit can apply well
after the first successful response. A mean synthesis rate
cannot justify a pathwise ceiling. A Poisson clock with
positive mean in a finite window assigns positive mass to
every finite count. Without a physical cap, one can then compare only tail probabilities.

\begin{prop}[An unchanged reactant can determine whether renewal is possible]\label{loc:learning-main-2991}
\label{learn:guards}
Net reaction columns, assigned potential differences, work
transactions and positive intrinsic rate constants need not
decide whether a system can restore its ability to change
routes after a required switch.
\end{prop}
\begin{proof}\label{loc:learning-main-2998}
Use a finite directed count model. For the current input
$z\in\{0,1\}$ a state is $(r,u,h,w)$, where the route
$r$ is absent or one of two types, $u,h$ are availability
and ordinary integrity bits and $0\le w\le3$ is integer
work. The required core is $(z,1,1,2)$. Keep work at
least one throughout recovery. The following candidate
changes each have intrinsic rate one.
\begin{itemize}
\item From $(r,1,1,2)$ with a present route, switch to
$(1-r,0,1,1)$.
\item With $r=z$ and $h=1$, charge from $w=1$ or $2$
to $w+1$ without changing the other coordinates.
\item With $r=z,u=0,w=2$, restore the availability bit
at cost one, provided the designated unchanged participant
is present.
\item At $w=2$, mend $h=0$ or replace an absent route by
$z$, each at cost one. Leave all other internal coordinates
unchanged.
\end{itemize}
These rules specify a finite generator by adding the enabled
rates and taking the negative row sum on the diagonal.
There are $3\cdot2\cdot2\cdot4=48$ states. Its bounded
exit rates ensure nonexplosion. Uniformisation with a rate
strictly above the maximum gives a Poisson sum of nonnegative
matrix powers. Hence transition mass in any positive
time is positive exactly when an enabled path exists,
including the empty path at the initial state.

To make the common material accounts explicit, encode the
route and each bit by one token in its current form. Use
three work tokens, full or spent. Charging consumes one
incoming full packet and emits its spent form. Restoration
uses one passive precursor and emits one waste token.
Each update conserves the total count across this
boundary. In quarter-work units assign value four to
a full internal work token, eight to an incoming full
packet and one each to a present route and either bit
in its active form. Give every remaining form value zero.
Charging then decreases total value by four, switching
by five, and restoration, mending or replacement by three.
This is a balance for the stipulated directed model.

In the first realisation require the aligned route as
the unchanged participant in restoration. In the second
require a distinct site absent initially and never
produced or imported. The participant occurs on both
sides of the reaction, so its net column and potential
contribution vanish. Both systems retain all the same
candidate columns and intrinsic rates. In the second system the enabled restoration rate is zero.

In the first system a mismatch permits a switch, recharging to two units, restoration and a second recharge to two units.
This reaches the opposite core with the requisite
availability restored. From a matched core, diagnostic loss of the availability bit, integrity bit or route
is repaired by the corresponding operation followed by
one charge. A one-unit work loss needs one charge.
Thus the two cores meet all four diagnostic tests and
the recurring switch test, with positive probability in the specified time windows. In the second system an initially present
route can change only by switching. That switch consumes
the availability bit, which can never rise again. Even
the single diagnostic loss of this bit is irreversible.
No function of the common net record can distinguish
these outcomes.
\end{proof}

Conservativity and thermodynamic consistency conditions
for finite reaction tables can be expressed using
stoichiometric data with the prescribed reaction directions
\citep{learnMueller}. The explicit assignment of catalysts
also plays a central role in food-generated autocatalytic
sets \citep{citeRaf}. The example isolates the extra
information needed about an unchanged participant. A fully
specified guarded generator contains it. Specifying which edges are enabled still leaves the timing undetermined. With independent
constant repair and failure rates $\rho,f$ and
$\rho+f>0$, integrating $\rho e^{-(\rho+f)t}$ gives
repair probability $\rho/(\rho+f)$. If neither clock can
ring, the repair probability is zero. Matched full
transition and observation laws give identical predictions
for each common admissible policy.

\section{Protecting behaviour and physical viability}\label{d:block:7}
Improving a prediction can consume the work needed to keep the system running. To separate these effects, we first differentiate the physical response at a fixed state. We then compare that response with the one obtained after paying for the update. A final test checks the actual endpoint, which the derivative alone cannot determine.

AFM first restricts the gradient to the coordinates available for learning. It then projects the resulting step onto the directions allowed by protection. The fraction of the squared step length that remains measures compatibility with the registered outputs. The AFM gain bound compares the proposed and protected updates from the same state and on the same outputs \citep{adaptAFM}. It counts what the underlying parameters retain, excluding any temporary correction to the deployed output.

\subsection{How physical margins respond to a parameter change}

Fix a physical action $u$, dwell time $\Delta>0$, the current posterior $\nu$ over the hidden physical state, and
predeclared bounded physical margin functions
$v_1,\ldots,v_m:\calS\to\mathbb R$, with negative values on
the failure state $\dagger$. Fix the current AFM and predictor state $\xi$ and define
the intervention mean
\begin{equation}\label{d:vtag:19}
F_u(\theta;\nu,\xi)=\nu e^{\Delta Q_{\theta,\xi,u}}
   \begin{bmatrix}v_1&\cdots&v_m\end{bmatrix}.
\end{equation}
When differentiating with respect to $\theta$, keep $\nu$ and $\xi$ fixed.
Varying $\theta$ in both $\nu$ and the law would confound a
parameter effect with a changed starting population. Work and
hazard events during the dwell are included in
$Q_{\theta,\xi,u}$. The discrete work debit and shield change
of an AFM transaction are handled separately below.

\begin{thm}[Sensitivity of the physical margins]\label{loc:learning-main-3107}\label{d:rV32}
Suppose each entry of the finite generator $Q_{\theta,\xi,u}$ is
continuously differentiable on an open neighbourhood of the
present $\theta$. Then $F_u$ is differentiable and, for
coordinate $j$,
\begin{equation}\label{d:vtag:20}
\frac{\partial F_u}{\partial\theta_j}
=\nu\left[\int_0^\Delta
e^{sQ_{\theta,\xi,u}}
\frac{\partial Q_{\theta,\xi,u}}{\partial\theta_j}
e^{(\Delta-s)Q_{\theta,\xi,u}}\,ds\right]
\begin{bmatrix}v_1&\cdots&v_m\end{bmatrix}.
\end{equation}
This Jacobian gives VCM the derivative of each conditional mean physical margin. Individual random jumps need not be differentiable. For any
differentiable scalar loss $\phi$ on the margin vector,
\begin{equation}\label{d:vtag:21}
\nabla_\theta(\phi\circ F_u)
=J_u^{\mathsf T}\nabla\phi(F_u),\qquad
\operatorname{rank}J_u\le\min\{m,\dim\theta\}.
\end{equation}
\end{thm}
\begin{proof}\label{loc:learning-main-3130}
On a finite state space the matrix exponential is an entire
function of its matrix entries. Differentiate its power series,
or equivalently differentiate the matrix differential equation
$\dot P=P Q_{\theta,\xi,u}$ with $P(0)=I$ and solve the resulting
variation-of-constants equation. This yields the Duhamel
integral \eqref{d:vtag:20}. Multiplication by the fixed row $\nu$ and margin
matrix preserves differentiability. The chain rule gives the
first identity in \eqref{d:vtag:21}. The rank bound follows from the
$m\times\dim\theta$ matrix dimensions.
\end{proof}

Equation~\eqref{d:vtag:20} relates a parameter change to the expected physical response. The controller still needs to estimate $Q$ or $J$.
Both estimates require paid observations. A Frequent Directions sketch can compress the measured sensitivity rows, subject to
the deterministic sketch and leakage hypotheses of AFM
\citep{adaptAFM}. The sketch cannot infer a row-space direction
that physical observations never excite.

\begin{thm}[Estimating Jacobian rows for the AFM sketch]\label{loc:learning-main-3151}\label{d:rV33}
Fix a target context, action, decision-epoch posterior,
and AFM state during one finite challenge. Let the
registered physical
response $F_i(\theta;\nu,\xi)$ in \eqref{d:vtag:19} have a
third derivative along the coordinate direction bounded by $M_i$
on every segment
$[\theta-h e_j,\theta+h e_j]$.
For each coordinate $j\le d$ and sign
$\sigma\in\{-,+\}$, the incumbent constructs
$n$ fresh protected aliquots and sets their physical parameters to $\theta+\sigma h e_j$.
Each aliquot is prepared in the same declared
protected microreactor condition and returns
a bounded outcome in $[-V_i,V_i]$ while the
incumbent retains its constitutive route.
The incumbent pays for each test from its work store. The store is never reset during the sequence, so a shortage can halt testing.
Fix $h>0$ before sampling, take $n\ge1$ and $0<\eta<1$. Let the aliquot's staged
mean $S_{ij}^{\sigma}$ satisfy the
generator-derived transfer bound
\begin{equation}\label{d:vtag:21a}
|S_{ij}^{\sigma}
-F_i(\theta+\sigma h e_j;\nu,\xi)|
\le\beta_{ij}^{\sigma},
\end{equation}
where $\beta_{ij}^{\sigma}$ includes the
initial-state and channel-rate differences
as in \eqref{d:vtag:7c}, multiplying that unit-range bound by $V_i$ for a signed margin in $[-V_i,V_i]$. Potential aliquot outcomes are
conditionally independent within the fixed
regime under these standardised local
preparations. The controller observes only the prefix it can afford and survive. Define
\begin{equation}\label{d:vtag:21b}
\widehat J_{ij}=
\frac{\bar Z_{ij}^{+}-\bar Z_{ij}^{-}}{2h},
\qquad
r_{n}=
\sqrt{\frac{\log(4md\,n(n+1)/\eta)}{2n}} .
\end{equation}
With probability at least $1-\eta$,
simultaneously for all $i,j$ and every
physically observed $n$,
\begin{equation}\label{d:vtag:21c}
|\widehat J_{ij}-J_{ij}|
\le
\frac{2V_i r_n}{h}
+\frac{\beta_{ij}^{+}+\beta_{ij}^{-}}{2h}
+\frac{M_i h^2}{6}
=:\delta_{ij}(h,n).
\end{equation}
The three terms bound sampling error, transfer error and curvature error, respectively. More samples reduce the first term. If $\delta=\max_{ij}\delta_{ij}$,
$E=\widehat J-J$ obeys
$\|E\|_{\rm op}\le\sqrt{md}\,\delta$.
Run a Frequent Directions sketch $B$ of size $\ell$ on the actually acquired rows of $\widehat J$, with $0\le k<\ell\le m$. In the covariance comparison, $J$ and $\widehat J$ refer to precisely these same rows. For the full $m$-row conclusion all $m$ rows must be acquired. Write $\widehat J_k$ for a best rank-$k$ approximation in Frobenius norm. Then
\begin{equation}\label{d:vtag:21d}
\|J^{\mathsf T} J-B^{\mathsf T} B\|_{\rm op}
\le
\frac{\|\widehat J-\widehat J_k\|_F^2}
     {\ell-k}
+2\|J\|_{\rm op}\|E\|_{\rm op}
+\|E\|_{\rm op}^2 .
\end{equation}
The cost of preparing aliquots for both signs, writing parameters, sensing, storage and sketch operations enters the work balance in \eqref{d:vtag:2}. The bound
does not assume a reset of the incumbent or
grant the system an exact $J$.
\end{thm}
\begin{proof}\label{loc:learning-main-3222}
For any one $i,j,\sigma,n$, Hoeffding's
inequality for a mean of variables with
range width $2V_i$ gives
$\Prob(|\bar Z-S|>2V_i r_n)
\le 2e^{-2nr_n^2}
=\eta/[2md\,n(n+1)]$.
The union of the error events over both signs, $m$ outcomes,
$d$ coordinates, and all $n\ge1$
has probability at most $\eta$.
On the complementary event, the two sample-mean errors contribute at most $2V_i r_n/h$
to the central difference, and \eqref{d:vtag:21a}
contributes at most
$(\beta_{ij}^++\beta_{ij}^-)/(2h)$.
Taylor's theorem with the declared
third-derivative bound makes the
central-difference bias at most
$M_i h^2/6$, proving \eqref{d:vtag:21c}.
The Frobenius bound gives
$\|E\|_{\rm op}\le\|E\|_F
\le\sqrt{md}\delta$.

The deterministic covariance bound for Frequent Directions \citep{adaptFD}
on the rows actually streamed gives
$\|\widehat J^{\mathsf T}\widehat J
-B^{\mathsf T} B\|_{\rm op}
\le\|\widehat J-\widehat J_k\|_F^2/(\ell-k)$.
Since
$\widehat J^{\mathsf T}\widehat J-J^{\mathsf T} J
=J^{\mathsf T} E+E^{\mathsf T} J+E^{\mathsf T} E$,
the triangle and operator-norm inequalities
prove \eqref{d:vtag:21d}. None of these matrix inequalities
identifies an unmeasured direction.
\end{proof}

The sketch $B$ in \eqref{d:vtag:21d} stores a bounded summary of the measured sensitivities of the viability margins. VCM uses its rows to evaluate loss and uncertainty and to prioritise sensing. The covariance of the records protected by AFM may differ.
Only a physical behaviour that passes the
paid causal admission and AFM validation
rules in \eqref{d:vtag:32d} contributes its registered
behaviour row to AFM's protected sketch.
Protecting an urgent response too soon could block the very direction needed to learn the repair.
In the finite example combining AFM and VCM, all four
rows are measured and enter \eqref{d:vtag:32e},
while only the first repair behaviour, admitted independently, supplies the rank-one protected row. Once the second channel passes its own paid admission test, VCM keeps both rows protected until the evidence justifies release.

A fixed positive transfer allowance $\beta$ at both signs contributes $\beta/h$ to this error bound. Smaller offsets can therefore enlarge the bound even if the actual derivative is exact. For example, an equal additive bias at both settings cancels in the difference. A matched microreactor can reduce the certified allowance before sketching.

For changing contexts and $V_i>0$, first normalise each signed observation $Z$ to $(Z+V_i)/(2V_i)$. If $D^\sigma$ bounds drift of this normalised mean for sign $\sigma$, as in \eqref{d:vtag:16}--\eqref{d:vtag:17}, add $2V_i D^\sigma$ to that sign's error in physical units. Here $D^\sigma$ is averaged over its sampled times and the window uses the applicable simultaneous sampling radius. The extra derivative allowance in \eqref{d:vtag:21c} is $V_i(D^++D^-)/h$. A zero range contributes no drift. For nonbinary observations the same generator estimate holds for a normalised payoff in $[0,1]$ and the same sampling argument uses its unit range.

\par\Needspace{5\baselineskip}\noindent\textit{Matching a test sample to the working system.}\enspace The transfer term vanishes when the trial and the target have the same initial law, generator and scheduled transitions for the quantities being measured. The construction below uses a separate test unit. We count the material it uses, the work it consumes and the time for which the incumbent must remain in service.

\begin{lem}[Matched samples for the two-channel system]\label{loc:learning-main-3296}\label{d:rV34}
In this finite construction, activate the single bounded slot for a nonessential protected test unit $\mathsf T$. Using its active constructor and passive feedstock, the incumbent builds an empty test shell at a fixed positive reaction rate and a positive work cost. It fills the
shell's work register to the same finite
cap $W$ by $W$ counted positive-rate
fuel-input jumps, copies the current
constructor mechanism and the two
registered damage-stock preparations
into it at positive material and work
cost, writes a predeclared test
parameter $\theta\pm h e_j$ at positive
cost, and later pays to read and
dispose of the unit.

The construction rule is the same for every catalyst. It has no access to the future regime, the test result or the eventual success of the target.
More explicitly, when $\mathsf T=\varnothing$
the shell reaction creates a shell at
rate $\kappa_{\rm sh}>0$ and target-work
debit $b_{\rm sh}>0$. Constructor and
damage-preparation reactions copy the
current active mechanism and prepare the two registers with one unit of stock each from
passive feedstock at rates
$\kappa_{\rm ct},\kappa_{\rm dt}>0$
and positive target-work debits
$b_{\rm ct},b_{\rm dt}$.
The test fuel channel increments its
own register by one up to $W$ at
rate $\rho_{\rm T}>0$ per admitted
energy packet. A parameter-write
reaction chooses one of the finite
predeclared settings $\theta\pm h e_j$
at rate $\kappa_{\rm wr}>0$ and
positive target-work debit $b_{\rm wr}$.

The stage, exposure, and readout
reactions have the registered finite
rates and positive debits. A disposal
reaction at rate $\kappa_{\rm dis}>0$
debits $b_{\rm dis}>0$ from target work,
exports the test material and any
remaining test work, and empties $\mathsf T$. A reaction is disabled whenever the available work falls below its required debit. These transitions extend the
generic table \eqref{d:vtag:1} on its already
declared $\mathsf T$ coordinate.
The test unit has its own work register,
constructor-loss clock, repair debits,
fuel input, two damage stocks,
candidate slot $p_{\rm T}$,
apparatus bit $a_{\rm T}$,
single-use assay pocket
$\chi_{\rm T}$, and bounded
probe counts $N_{\rm T}^{\pm}$.

Its candidate-copy, load, probe,
quench, promotion, apparatus-renewal,
and close channels follow the same templates and use the same guarded reactions of positive cost as in \eqref{d:vtag:1},
applied to these local registers.
Before the first local copy, pay for apparatus renewal from the shell's work register and admit the required replacement fuel. Include this preparation and any necessary refill in the schedule. The shell also supplies a declared finite
number of local shadow-memory sites for the
bundle's controller phase. These sites are imported with the shell. They provide neither free memory for the target nor a second external controller.
For each prespecified action bundle
$b\in\{\mathrm{no\mbox{-}op},
\mathrm{CR},\mathrm{AFM{+}CR}\}$,
the test unit's finite controller phase also reproduces the target bundle's waiting time, parameter write, full-output node write and verification, computation and post-action reactions, with the same clocks and work costs.
These physical trials measure survival under the bundle while leaving the target's parameter and protected records unchanged.

The target
separately pays to construct, control,
and read the test unit.
Conditional on the \emph{realised} challenge mode, the test unit's local baseline generator on those coordinates is
the same finite reaction generator as
the target at the corresponding
registered post-evaluation state and
parameter. For action-value coupons,
the equality extends to the complete
registered bundle generator, including
the shadow transaction and physical
failure branches. Failure of the test unit is recorded as the common value $-1$ on all four
margins and does not kill the incumbent.

Run each coupon on an actual draw
from an earlier challenge, using the same staged
mark protocol and observable old
orientation as the target's next
challenge. After the stage mark, both coupon and target pay to evaluate the bundles on the same finite schedule. The operation count is fixed in advance, independently of the coupon outcome, and the reserve covers the entire schedule. Both then take a mode-neutral discrete viability reading and activate a prepaid monitor of finite capacity. Counted fuel inputs restore the registered full store \emph{before} the baseline forecast, weight calculation or action.
The observable cell records whether these operations finish with the system alive. In this example, choose the fuel and survival law to be independent of the hidden mode, so
the completion probability of this common preparation conditional on the registered mark is positive and the same in every mode. Match the entire retained local state law given mode and cell, including all clock phases and records used by the bundle.

The evaluation's work and latency
belong to this prefix. The later
action-specific AFM write and
challenge belong to each action-value
coupon's full generator.
Keep only the predeclared
observable mark cell. The incumbent pays for and discards any nonproductive coupon. The
challenge draws are independent under
the declared stationary family, and
the target's future mode is never
sampled or revealed during acquisition.
Before a future decision, the incumbent
pays for readout and the monitor,
then monitors the refill. With positive probability, its work, constructor, damage stocks and staged context return to the same registered ready state. Then,
conditional on the same observable
mark cell, the protected test law and
the future target counterfactual law
have equal initial distributions and
equal generators for \emph{all four}
VCM margins. Thus \eqref{d:vtag:21a} has
$\beta_{kj}^\pm=0$ for every
$k\in\{w,c,d_1,d_2\}$ and
$j\in\{1,2\}$ in this witness.
If a stage or target rate differs,
use \eqref{d:vtag:7c} for each signed margin
and \eqref{d:vtag:7e} for a paired effect.
Agreement between samples alone does not establish a match.
\end{lem}
\begin{proof}\label{loc:learning-main-3457}
The finite auxiliary state consists of one test
slot, work register $0,\ldots,W$,
constructor bit, two three-state
damage stocks, bounded candidate,
apparatus, pocket, and probe-count
registers, the finite rational
parameter list, action and transaction
phase, assay phase, and one mark.
Each admitted fuel input adds a packet.
Construction, writing, readout and
disposal each have a positive rate
and the stated positive debit. For the target and
test-unit work registers together,
put $w_{\rm tot}=w+w_{\rm T}$
while the test unit is present and
$w_{\rm T}=0$ otherwise. Its exact
pathwise balance is
\begin{equation}\label{d:vtag:21e}
\begin{aligned}
w_{\rm tot}(t)&=w_{\rm tot}(0)
+N_f^{\rm target}(t)+N_f^{\rm T}(t)
-\sum_j b_jN_j(t)
\\&\quad{}-\sum_k C_{{\rm learn},k}(t)
-\sum_k C_{{\rm ctrl},k}(t)
-W_{\rm export}(t),
\end{aligned}
\end{equation}
where the sum covers all reactions that consume work in the target or the test unit, including repair,
construction, assay, promotion,
renewal, write, readout, and disposal,
and the learning and control sums range over target
transactions in \eqref{d:vtag:2b} and their test-unit counterparts,
counting all instructions executed through $t$, including
unfinished and aborted prefixes. The quantity
$W_{\rm export}$ counts work removed on disposal. Induction
over the augmented sequence gives the identity, which
reduces to \eqref{d:vtag:2} when $\mathsf T$ remains empty.
A controller reset supplies neither energy nor material to the test unit.

The test material has a separate balance. A shell contains fixed physical sites,
but no constructor, prepared damage-stock packet,
candidate, operative apparatus, or loaded assay
substrate before their respective paid reactions.
A single damage-preparation reaction imports one
composite packet carrying both registered stock
sites. Subsequent damage and repair relabel those sites without creating another packet. Write
\[
Z_{\rm T}=(S_{\rm T},C_{\rm T},H_{\rm T},
P_{\rm T},A_{\rm T},X_{\rm T})
\]
for the occupancies of the shell, constructor, prepared stock packet, candidate, apparatus and assay substrate, respectively. All six coordinates
are zero when $\mathsf T=\varnothing$.
Let $e_j$ be the coordinate unit vectors in this
order. Constructor copying and stock preparation
occur only once per shell in its preparation phase,
respectively filling empty constructor and stock
sites. Local damage, repair, and challenge channels
require both sites to have been prepared. Count only
admitted local jumps. A local constructor loss leaves
a failed shell available for disposal. No further
local copy, test, or promotion follows that failure.
Directly from the augmented channels,
\begin{equation}\label{d:vtag:21f}
\begin{aligned}
Z_{\rm T}(t)=Z_{\rm T}(0)
{}&+e_1N_{\rm sh}+e_2N_{\rm ct}
+e_3N_{\rm dt}+e_4N_{\rm build}^{\rm T}
+e_5N_{\rm renewal}^{\rm T}
+e_6N_{\rm load}^{\rm T}\\
&-e_2N_{\rm constructorloss}^{\rm T}
-e_4\bigl(N_{\rm candloss}^{\rm T}
+N_{\rm discard}^{\rm T}
+N_{\rm promotion}^{\rm T}\bigr)\\
&-e_5\bigl(N_{\rm promotion}^{\rm T}
+N_{\rm apparatdecay}^{\rm T}\bigr)
-e_6N_{\chi\downarrow}^{\rm T}
-\sum_{s\le t:\,\mathrm{disposal}}Z_{\rm T}(s-).
\end{aligned}
\end{equation}
Here $N_{\rm sh},N_{\rm ct},N_{\rm dt}$ count
shell construction, constructor copying, and
the composite damage-stock preparation.
The final sum exports exactly the local packets
present immediately before each disposal.
Local promotion transfers its candidate packet
to the active role, exports the displaced active
constructor and apparatus packets, and therefore
leaves $C_{\rm T}=1$ while removing $P_{\rm T}$
and $A_{\rm T}$. Count each transition to an empty pocket
from a loaded one in $N_{\chi\downarrow}^{\rm T}$, including
an apparatus renewal that clears the pocket after decay.
If the pocket is occupied up to disposal, count its substrate
only in the final disposal sum.

The scalar packet conservation law makes the
external boundary explicit. Set
$M_0=P+A_c+a+\chi$ and
$M_{\rm T}=\mathbf1^{\mathsf T} Z_{\rm T}$.
Write $I$ and $E$ for cumulative imports and exports. Subscript $0$ denotes the target and $\mathrm T$ the test unit. For the target define
\[
\begin{aligned}
I_0&=N_{\rm build}+N_{\rm renewal}+N_{\rm load},\\
E_0&=N_{\rm candloss}+N_{\rm discard}
+2N_{\rm promotion}+N_{\rm apparatdecay}
+N_{\rm constructorloss}+N_{\chi\downarrow}.
\end{aligned}
\]
For the test unit define
\[
\begin{aligned}
I_{\rm T}&=N_{\rm sh}+N_{\rm ct}+N_{\rm dt}
+N_{\rm build}^{\rm T}+N_{\rm renewal}^{\rm T}
+N_{\rm load}^{\rm T},\\
E_{\rm T}&=N_{\rm constructorloss}^{\rm T}
+N_{\rm candloss}^{\rm T}
+N_{\rm discard}^{\rm T}\\
&\quad+2N_{\rm promotion}^{\rm T}
+N_{\rm apparatdecay}^{\rm T}
+N_{\chi\downarrow}^{\rm T}\\
&\quad+\sum_{s\le t:\,\mathrm{disposal}}
\mathbf1^{\mathsf T} Z_{\rm T}(s-).
\end{aligned}
\]
Thus, at every pre-absorption time,
\begin{equation}\label{d:vtag:21g}
\begin{aligned}
M_0(t)+M_{\rm T}(t)
&=M_0(0)+M_{\rm T}(0)\\
&\quad+I_0(t)+I_{\rm T}(t)-E_0(t)-E_{\rm T}(t).
\end{aligned}
\end{equation}
The complementary reservoir loses the imported
packets and gains the exported packets. Fixed
memory and parameter sites are part of the shell
or target boundary. Writing to them costs work and leaves the packet count unchanged. Equation~\eqref{d:vtag:21g} is a
coarse-grained material identity for the declared
packets, while \eqref{d:vtag:21e} separately counts usable work.
Both follow by induction over the same augmented
jump sequence. In particular, disposal cannot
erase residual candidate, apparatus, substrate,
constructor, or prepared-stock material without
recording its export.
If $m_{\rm T}$ is the number of occupied local
shadow-memory slots, taken as zero when the shell
is absent, its separate capacity balance is
\begin{equation}\label{d:vtag:21h}
m_{\rm T}(t)=m_{\rm T}(0)
+\sum_{o\in\mathcal O}\Delta m_oN_o^{\rm T}(t)
-\sum_{s\le t:\,\mathrm{disposal}}m_{\rm T}(s-),
\qquad 0\le m_{\rm T}(t)\le M_{\rm T}.
\end{equation}
Here $M_{\rm T}$ without a time argument denotes the test unit's fixed memory capacity. The target and test-unit slot guards apply
separately. Local shadow state is discarded
with its shell. It never becomes a target AFM
record merely because a coupon succeeded.

At a completed post-mark preparation, both
registered local microstates have
$w=W$, an operative constructor, and
$d_1=d_2=1$. In the two-channel instance of
Lemma~\ref{d:rV52}, substitute
$\mu_{i,e}(c,\theta)=r_i(\theta_i)$ and $r_{i,c}=b_i$
for the enabled repair rates and debits in \eqref{d:vtag:1},
for $i=1,2$. The copy debit $b_c$ is separate.
The template matches these rates and prices as well as the
damage, constructor-loss and input rates $h,d_C,\rho$ and
the entire physical rate and cost table of the registered target
bundle. The test and target clocks are separate, with the same
conditional generator.

Both runs use the same staged protocol and independent draws
from the same stationary challenge law. In mode $e$, the joint mass of the recorded cell and successful preparation is proportional to
the prior times the cell likelihood. The remaining preparation
factor, including survival and monitored refill, cancels on
normalisation because it is independent of the mode. Hence both
runs have the same posterior in the cell. Thus the
post-mark initial laws and
generators coincide, and \eqref{d:vtag:7c} and
\eqref{d:vtag:7e} give zero single-margin and
paired-effect transfer error. A finite
prescribed sequence of successful
construction, fuel, stage, readout,
disposal, target survival, and
ready-return jumps has positive
probability because every required
rate and mark probability is
positive. The sequence can be completed within finite work and time limits. No coupon receives the
hidden mode or a future outcome.
\end{proof}

\subsection{Which changes can the instrument resolve?}
\label{learn:geometry}

A controller can restrict its own future updates by measuring how interventions change its physical margins. The useful restriction depends on three questions.
Which parameter directions appear in the readings? How
much of that information can be obtained before the
measurements exhaust the reserves? How much can the
controller then change without losing the protected
function?

\paragraph{Direction and rank.}
Fix a context and the conditioning specified in
\eqref{d:vtag:19}. Write $F\colon\mathbb R^d\to\mathbb R^m$
for the intervention response and $J$ for its derivative
at the working point. For every differentiable scalar
risk $r$ on the outputs,
\[
 \nabla(r\circ F)=J^\top\nabla r(F).
\]
Taking $r(y)=a^\top y$ for all $a$ shows that the set of
these gradients is precisely the row space, of dimension
$\operatorname{rank}J$. A fixed scalar readout contributes
at most one direction there. Any linear combinations of
the measured rows still vanish on their common kernel,
even if the coefficients are chosen from the readings.
Differentiating a rule that changes those coefficients
would introduce an additional term.

\begin{prop}[A scalar comparison can miss a physical conflict]\label{loc:learning-main-3691}
\label{learn:gap}
Even when a scalar update is fully compatible with the protected directions, it may be impossible to improve two physical margins simultaneously.
\end{prop}
\begin{proof}\label{loc:learning-main-3696}
At the origin, take $F(\theta)=(1+\theta,1-\theta)$, scalar
loss $-\theta$, availability $A=I$ and free projector $\Pi=I$.
Every positive step improves this loss and the retained
fraction is one. The second margin falls. A negative step
lowers the first. No nonzero step improves both.
\end{proof}

One way to test a proposed step $v$ is to require
$\widehat Jv\ge\gamma\one$ with $\|v\|\le R$. Suppose
the gradient of each component has Lipschitz constant $L$
on the segment. An operator error at most $\delta$ implies
\begin{equation}\label{learn:cone}
 \min_i F_i(\theta+v)\ge\min_i F_i(\theta)
       +\gamma-\delta R-\tfrac12 LR^2.
\end{equation}
Indeed, integrate each gradient against $v$, bound the
change at fraction $t$ by $Lt\|v\|^2$ and subtract the
estimation error. This test compares the minima of the mean responses.
For example, two margins initially equal to zero may
end at $(2,-1)$ or $(-1,2)$ with equal chances. Each mean
then rises while the minimum realised margin falls.

For a concrete resolution bound, consider $n$ matched
replicates per input coordinate of a forward difference with spacing $h>0$. Assume the raw difference in each
output lies in $[-B,B]$ and has the correct mean
$F_i(\theta+he_j)-F_i(\theta)$. Independence is needed here
only across repetitions of the particular entry. The
centred average has two-sided tail at most
$2\exp(-nt^2/(2B^2))$ at $t>0$ for $B>0$, with zero noise
if $B=0$. Taylor's bound divided by $h$ is $Lh/2$.
A union bound over the $md$ entries and the Frobenius bound on the operator norm give
\[
 \delta=\sqrt{md}\left(\frac{Lh}{2}
        +\frac{B}{h}\sqrt{\frac{2\log(2md/\alpha)}{n}}\right)
\]
with confidence $1-\alpha$. For $R>0$ put
$Z=(\gamma-LR^2/2)/(R\sqrt{md})-Lh/2$.
If $Z>0$, taking
$n>2B^2\log(2md/\alpha)/(h^2Z^2)$ certifies strict
improvement in \eqref{learn:cone} for every measured step
meeting the test. A nonpositive $Z$ makes this strict
certificate impossible at the stated spacing.
At a minimum debit $c$ per paired observation supplying
all outputs, the observations alone cost at least $ndc$.
The bound presumes funded pairs and cannot ensure the existence of a nonzero step satisfying the test.

\begin{thm}[Learning which parameter changes to allow]\label{loc:learning-main-3746}
\label{learn:rank}
In the same context suppose that each of $n$ probes in
direction $j$ gives the physically recorded column
\[
 Y_{jk}=Je_j+\beta_{jk}+\xi_{jk},\qquad
 \|\beta_{jk}\|_\infty\le b,\qquad
 \|\xi_{jk}\|_\infty\le\sigma .
\]
Take $n\ge1$, $b,\sigma\ge0$ and $0<\alpha<1$. For each entry, assume that the noise is centred conditional on the preceding probe history. The probes must be restorable to
the comparison baseline. Use their column averages to form
$\widehat J$. Put
\begin{equation}\label{learn:noise}
 \varepsilon=b+\sigma\sqrt{2\log(2md/\alpha)/n},
 \qquad \delta=\sqrt{md}\,\varepsilon .
\end{equation}
Suppose $J$ has rank $r$, $1\le r<d$, and smallest
positive singular value at least $\gamma>2\delta$.
Let $P$ project onto the right singular vectors of
$\widehat J$ with singular values strictly above $\delta$,
and write $Q=I-P$ for the free projector in this calculation. On a common event of probability at least
$1-\alpha$,
\[
 \|\widehat J-J\|_{\rm op}\le\delta,\qquad
 \operatorname{rank}P=r,\qquad
 \|JQg\|\le2\delta\|Qg\|\quad\text{for all }g .
\]
For a proposal $\|g\|\le G$ set $u=Qg$ and
$\widehat\kappa=\|u\|^2/\|g\|^2$, taking zero at $g=0$.
Assume the physical margin change at every fraction $t$
of the movement has linear part $tJu$ and componentwise
remainder bounded in absolute value by $Lt^2\|u\|^2/2$.
Then the movement costs at most
\begin{equation}\label{learn:slack}
 2\delta G\sqrt{\widehat\kappa}+LG^2\widehat\kappa/2
\end{equation}
in any such margin at any prefix. If the expansion is
only for mean responses, the bound is only on those means.
\end{thm}
\begin{proof}\label{loc:learning-main-3786}
The conditional exponential bound for one noise entry
at tilt $z$ is $\exp(z^2\sigma^2/2)$. Iteration over
the $n$ records and optimisation at each tail give an
absolute error at most $\varepsilon$ after including bias,
except with probability at most $\alpha/(md)$.
The deterministic case $\sigma=0$ follows directly.
Take the union and bound the operator norm by the square
root of the sum of squared entries. If completion can
depend on the outcomes, apply this argument on the
potential sequences and intersect with the event of
physical completion. The unconditional error bound still applies.

On the true $r$-dimensional right singular subspace, the estimated operator has norm at least $\gamma-\delta$ on every unit
vector. On the true kernel it has norm at most $\delta$.
If the estimated subspace above the threshold had dimension greater than
$r$, it would meet the kernel nontrivially. If its dimension were smaller, its orthogonal complement would intersect the true support nontrivially. Either case would contradict the norm bounds. On the estimated
complement $\|\widehat Ju\|\le\delta\|u\|$, so the
triangle inequality gives the assertion for $J$.
Applying the prefix estimate and
$\|u\|\le G\sqrt{\widehat\kappa}$ proves
\eqref{learn:slack}, with equality in this last norm bound at full compatibility when $\|g\|=G$.
\end{proof}

A finite implementation must also bound the numerical error in the matrix calculation.
If the implemented matrix has additional operator error
$\xi$, take $\gamma>2(\delta+\xi)$ and cut at $\gamma/2$.
The same subspace argument places its first $r$ singular values at or above $\gamma-\delta-\xi$ and the remaining ones at or below $\delta+\xi$. Thus finite intervals strictly
separating the two groups suffice. If the nominal filtered
step is $u$ but the issued step differs from it by at most
$\eta$ and $\|J\|\le M$, the bound becomes
\[
 2(\delta+\xi)\|u\|+M\eta+
       \tfrac12 L(\|u\|+\eta)^2
\]
on the enlarged segment. The instrument must provide these numerical bounds and cover the cost of computing them. The controller defers any change requiring this certificate until it completes the first batch. It then uses the measured operator to update the set of allowable directions. The statistical bound can be reused for arbitrarily many proposals while the operator and response law remain unchanged. Each operation still requires adequate resources and physical margins. The fraction in \eqref{learn:slack}
has the algebraic form of the AFM projection fraction
only when availability is the identity and $Q$ is the
actual admissible projector.

\begin{cor}[A finite interval of affordable precision]\label{loc:learning-main-3841}
\label{learn:window}
Let $w_p$ cover the work of one probe and return, including waiting, and let $w_s$ cover the cost of recording the result. Let $w_I,w_R$
cover gate installation and the revision, including
their restoration. Assume these are upper bounds for
gross prefix expenditure. Let $d_p$ bound each nonwork
loss per probe and record through all their prefixes,
and let $d_I$ cover all other losses outside the final
movement, including installation. With no intervening
repair, write
\[
 B=\sqrt{md}\,b,\quad
 C=\sqrt{2md\log(2md/\alpha)}\,\sigma,\quad
 D=d d_p,\quad w=d(w_p+w_s).
\]
A sufficient pre-probe test from initial work $e_0$
and minimum initial slack in the nonwork margins $s$ is
\begin{align*}
 e_0-e_{\min}&>nw+w_I+w_R,\\
 \gamma&>2(B+C/\sqrt n),\\
 s&>Dn+d_I+2G(B+C/\sqrt n)+LG^2/2 .
\end{align*}
These sufficient conditions apply on the coverage event of Theorem~\ref{learn:rank} and presume that the measurements are obtained. This test uses the exact projector. Use the enlarged
movement bound above when needed.
\end{cor}
\begin{proof}\label{loc:learning-main-3867}
The first inequality leaves positive work slack at
every prefix and the second is the rank test. Subtract
$Dn+d_I$ and apply \eqref{learn:slack} with
$\widehat\kappa\le1$ for the third. The separate allowance
$d_I$ can be set to zero when already included in the other
charges. An overlooked installation loss can exhaust the remaining slack even if the rank estimate is exact and the proposed step is zero. With intervening credits,
check each gross debit minus the credits already received
at that prefix.

For $D>0$ and $GC>0$, the variable part $Dn+2GC/\sqrt n$
has derivative $D-GCn^{-3/2}$ and strictly positive
second derivative. Its real minimum is
$3(DG^2C^2)^{1/3}$ at $n_*=(GC/D)^{2/3}$.
Among eligible positive integers, compare the largest one no greater than $n_*$ and the smallest one at least as large as $n_*$. If only one exists, use that one. This includes an eligible integer
minimiser exactly at $n_*$. If $\gamma\le2B$, no count
meets the gap test. Otherwise it requires
$n>(2C/(\gamma-2B))^2$. For $w>0$, work requires
$n<(e_0-e_{\min}-w_I-w_R)/w$, and at zero $w$ only
the fixed charges remain. With $D=0<GC$ the objective
decreases, so use the largest eligible count when it
exists. Without a cap its infimum need not be attained.
For $GC=0$ use the smallest eligible count.
This optimises the stated sufficient test for the
declared probes.
\end{proof}

\begin{cor}[A threatened margin in a second context]\label{loc:learning-main-3898}
\label{learn:transition}
Retain the old projector complement $Q$ and error
$\delta_0$. Independently of the proposed movement,
obtain a second covered matrix with error $\delta_1$.
Let $j$ be the transpose of the true row for the threatened margin,
$\widehat j$ the estimate and $a=Q\widehat j$.
For $v=\eta a$, $\eta\ge0$, with the segment bounds
in both contexts, the new margin gains at least
\[
 \eta\|a\|(\|a\|-\delta_1)
    -\tfrac12 L_1\eta^2\|a\|^2.
\]
Each old margin changes in absolute value by at most
$2\delta_0\eta\|a\|+L_0\eta^2\|a\|^2/2$.
\end{cor}
\begin{proof}\label{loc:learning-main-3914}
Orthogonality gives $\widehat j^\top a=\|a\|^2$.
The error on a single row is at most the operator
error. Apply Cauchy--Schwarz to the perturbation and Theorem~\ref{learn:rank} to the old rows, then account for the remainder on each segment. These bounds hold on the common
coverage event. When $\|a\|>\delta_1$, sufficiently
small positive $\eta$ gives a strict gain subject to
all other costs and margins.

For the exact old kernel with projector $Q_0$, the
maximum first-order gain in a ball of radius $G$
is $G\|Q_0j\|$, by Cauchy--Schwarz and the unit vector along $Q_0j$ when this vector is nonzero. When $a=0$ the
linear gain on the estimated kernel is at most
$G\delta_1$. Curvature can still produce a gain.
At the origin the rows of $1+x_1$ and
$1+x_1+x_2^2$ coincide. Moving along the second
axis preserves the first output and gains $x_2^2$
on the second.
\end{proof}

\subsection{Joint protection of function and viability}

Let $A$ and $\Pi$ be the orthogonal projectors onto available
and admissible directions, with $\Pi A=\Pi$. Specify which
registered functions of \eqref{d:vtag:19} are protected.
Protecting a difference of two outputs, for example, leaves
room for a common increase. Requiring zero directional
derivative of each output separately would preclude that
increase at first order.

For a scalar loss $\ell$, write $g=\nabla\ell(\theta)$.
The comparison step from the same state is $d^0=-\alpha Ag$.
AFM accepts a projected step
$d=\widehat\lambda\Pi d^0$ at the certified scale
$\widehat\lambda$. For $d^0\ne0$ define
$\kappa=\|\Pi d^0\|_2^2/\|d^0\|_2^2$.
Let $\Delta_0$ and $\Delta_{\rm persistent}$ be the
respective gains on the same base loss, with the old
shield fixed in both comparisons. The accepted scale,
protection and final output checks remain necessary when
VCM supplies the loss.
Let $C$ be the exact work required by the accepted update and let
$D_C\nu$ be the physical posterior after that debit, before
the next dwell, defined only when the transaction is enabled.
Write $\xi'$ for the updated shield, sketch, traces, and model
state. The physical response is $F_u(\theta+d;D_C\nu,\xi^\prime)$. Using $F_u(\theta+d;\nu,\xi)$ would leave both the payment and the change in controller state out of the comparison.

\begin{thm}[A protected update with a physical cost]\label{loc:learning-main-3963}\label{d:rV35}
Require the AFM hypotheses for the accepted scalar update
and its actual registered functions \citep{adaptAFM}.
Take $\alpha>0$, $0\le\widehat\lambda\le1$,
$\Delta_0>0$ and two-sided Taylor remainders for $\ell$
at $d^0,d$ bounded by $L_\ell$ times half the squared step
norm, with $0\le\alpha L_\ell\le1$. Include also the
boundary case $\Pi g=0$ with no persistent movement.
The learning transaction and physical action must be enabled by
the work ledger \eqref{d:vtag:2}. Let $\widehat J$ be a
history-measurable estimate of \eqref{d:vtag:20}, with an event $G$
on which $\|\widehat J-J_u\|_{2\to2}\le\epsilon$.
Suppose every $F_{u,i}(\,\cdot\,;\nu,\xi)$ has
$L$-Lipschitz gradient
on the segment from $\theta$ to $\theta+d$. Let $\gamma$ be the required predicted gain in each margin and $r$ the bound on step length. Assume
\begin{equation}\label{d:vtag:22}
\widehat Jd\ge\gamma\mathbf1_m,\qquad
\|d\|_2\le r .
\end{equation}
On $G$, the same accepted transaction satisfies both
\begin{equation}\label{d:vtag:23}
\begin{gathered}
\frac{\Delta_{\rm persistent}}{\Delta_0}
   \ge\frac{\widehat\lambda\kappa}{3},\\
F_{u,i}(\theta+d;D_C\nu,\xi')
   -F_{u,i}(\theta;\nu,\xi)
   \ge\gamma-\epsilon r-\frac L2r^2-\Omega_i
\quad(1\le i\le m).
\end{gathered}
\end{equation}
Here the exact paid-transaction overhead is
\begin{equation}\label{d:vtag:24}
\Omega_i=
F_{u,i}(\theta+d;\nu,\xi)
-F_{u,i}(\theta+d;D_C\nu,\xi').
\end{equation}
The second inequality alone certifies strict improvement in every mean margin exactly when its right-hand side is positive for every component. The actual gains may be larger. The overhead
$\Omega_i$ comes from the same generator and debit map and may have either sign.
Neither inequality alone certifies pathwise survival. To compute the continuation probability, use the action-specific generator after charging for the transaction.
\end{thm}
\begin{proof}\label{loc:learning-main-4007}
For the scalar comparison, apply the stated AFM conditions. Since $\Delta_0>0$,
$Ag\ne0$. Orthogonality gives
$\langle g,Ag\rangle=\|Ag\|^2$ and the analogous
identity for $\Pi$. The two Taylor bounds imply
\begin{align*}
 \Delta_0 &\le\alpha(1+\alpha L_\ell/2)\|Ag\|^2
             \le 3\alpha\|Ag\|^2/2,\\
 \Delta_{\rm persistent}
 &\ge\widehat\lambda\alpha
 (1-\widehat\lambda\alpha L_\ell/2)\|\Pi g\|^2
 \ge\widehat\lambda\alpha\|\Pi g\|^2/2.
\end{align*}
Division gives the first assertion. At zero projection
both the persistent gain and the lower bound vanish, and
any real transaction still incurs its costs. For each
$i$, integrating the physical gradient at fixed
$(\nu,\xi)$ gives
$F_{u,i}(\theta+d;\nu,\xi)-F_{u,i}(\theta;\nu,\xi)
\ge(J_ud)_i-L\|d\|^2/2$.
On $G$, $(J_ud)_i\ge(\widehat Jd)_i-\epsilon\|d\|$.
Apply \eqref{d:vtag:22} and subtract \eqref{d:vtag:24}.
Write $a_i$ for the actual gain and $b_i$ for its lower bound
in \eqref{d:vtag:23}. Their difference is the sum of three
nonnegative terms,
\[
 (\widehat Jd)_i-\gamma,\qquad
 ((J_u-\widehat J)d)_i+\epsilon r,\qquad
 F_{u,i}(\theta+d;\nu,\xi)-F_{u,i}(\theta;\nu,\xi)
 -(J_ud)_i+Lr^2/2 .
\]
Thus $a_i>0$ exactly when the sum exceeds $-b_i$.
The bound alone allows equality $a_i=b_i$, so it certifies
strict gain only for $b_i>0$. Enlarging a valid Lipschitz bound
in the positive-step example below can make $b_i$ negative
without changing the action or its gain.
A conditional mean inequality
does not imply a bound on the lower tail of the physical
margin, so no pathwise conclusion is inferred.
\end{proof}

\begin{thm}[From a gain on the fitted loss to a bound on physical loss]\label{loc:learning-main-4037}\label{d:rV36}
Consider three states of an AFM transaction, namely the baseline, the comparator obtained without protection from the same starting state and the accepted state of the persistent base parameters. Denote them by $b,c,p$. Evaluate all three with the \emph{same frozen shield}. $p$ is the
accepted base parameter after the projected step,
before any new residual shield is deployed.
Suppose the hypotheses of the AFM bound on persistent
gain hold for a differentiable
internal surrogate loss $\widehat L$ and give
\begin{equation}\label{d:vtag:24a}
\widehat\Delta_p:=\widehat L_b-\widehat L_p
\ge c_{\rm AFM}\widehat\Delta_0,
\qquad
\widehat\Delta_0:=\widehat L_b-\widehat L_c>0,
\quad
c_{\rm AFM}=\widehat\lambda\kappa/3.
\end{equation}
Let $L_b,L_c,L_p$ denote the values of the scalar loss derived from physical viability evaluated at
the same three fixed-shield states, before
the new shield, work debit, and latency
change the physical starting state.
Assume the paid calibration gives
$|L_j-\widehat L_j|\le\epsilon_L$
for $j=b,c,p$. Let
$\Omega_L=L_p^+-L_p$ be the exact change
of accepted physical loss caused by the deployed residual shield, the work and time required by the transaction and other changes in physical state after the accepted base step, so $L_p^+$ is its
actual post-transaction value. Then
\begin{equation}\label{d:vtag:24b}
\Delta_{\rm phys}:=L_b-L_p^+
\ge c_{\rm AFM}\widehat\Delta_0
-2\epsilon_L-\Omega_L.
\end{equation}
If the right side is nonnegative and
$\widehat\Delta_0>2\epsilon_L$, the true
same-state comparator gain is positive and
\begin{equation}\label{d:vtag:24c}
\frac{\Delta_{\rm phys}}{L_b-L_c}
\ge
\frac{c_{\rm AFM}\widehat\Delta_0
-2\epsilon_L-\Omega_L}
{\widehat\Delta_0+2\epsilon_L}.
\end{equation}
For the proposed VCM scalarisation with frozen
nonnegative weights $\omega_k$, simultaneous
physical-margin errors $\epsilon_{F,k}$ give
the valid choice $\epsilon_L=\sum_k\omega_k\epsilon_{F,k}$.
Neither ratio is a pathwise survival guarantee.
\end{thm}
\begin{proof}\label{loc:learning-main-4090}
Adding and subtracting the two fitted values gives
$L_b-L_p\ge\widehat L_b-
\widehat L_p-2\epsilon_L$.
Subtract $\Omega_L$ and apply \eqref{d:vtag:24a} to
obtain \eqref{d:vtag:24b}. Likewise
$L_b-L_c\in[
\widehat\Delta_0-2\epsilon_L,
\widehat\Delta_0+2\epsilon_L]$.
The stated strict inequality makes this
denominator positive. Since the numerator is nonnegative, replacing the denominator by its upper bound gives a lower bound on the ratio, proving \eqref{d:vtag:24c}.
The weighted error claim follows by the
triangle inequality. Pathwise survival
depends on the killed generator and is
not inferred from a mean scalar loss.
\end{proof}

\begin{prop}[When protection and improvement are compatible]\label{loc:learning-main-4109}\label{d:rV37}
There are finite physical generators and endogenous
viability-derived behaviour maps for which AFM's projected
gradient, both strict VCM componentwise inequalities in
\eqref{d:vtag:23}, and a positive work margin coexist.
\end{prop}
\begin{proof}\label{loc:learning-main-4115}
Take two independent repair channels with rates
$r_i(\theta_i)=r_0+\theta_i$ on
$|\theta_i|<r_0/2$, and define $F_i(\theta)
=1-e^{-\Delta r_i(\theta_i)}$ as the probability of
repairing damage coordinate $i$ within a dwell.
At $\theta=0$ the two derivatives equal
$a=\Delta e^{-\Delta r_0}>0$.
Let the protected behaviour be
$\Phi=F_1-F_2$. Its local protected direction is
$(1,-1)$, so $\Pi$ projects onto $\operatorname{span}(1,1)$.
Choose the current scalar loss $\ell=-(F_1+F_2)$.
Then $g=(-a,-a)$ and $-\,\alpha\Pi g
=(\alpha a,\alpha a)$ is nonzero and improves both
physical response components for sufficiently small
$\alpha>0$. On a smaller compact neighbourhood, smoothness gives a positive radius on which the Taylor and retention bounds hold.
Here $g$ lies in $\operatorname{range}(\Pi)$, so
$d^0=\Pi d^0$ and the full comparator step can be accepted
with $\widehat\lambda=1$ on a sufficiently short certified
step. Its finite endpoint shield can be zero. Choose a work
capacity and initial reserve strictly larger than the finite costs of learning and repair, and a finite
time window in which enabled repair rates do not depend on
work above their guard. Trace and sketch updates have no
effect on these two physical channels in this example. The update still consumes work, although $\Omega_i=0$ for the registered
repair responses on that window. To verify the strict bounds in \eqref{d:vtag:23}, take $\Delta=r_0=1$, $A=I$, $0<\alpha\le1/4$ and $a=e^{-1}$. On the positive segment from zero to $d=(\alpha a,\alpha a)$ each margin has gradient Lipschitz constant at most one and $L_\ell=2$ suffices for the loss. With exact slopes set $\gamma=\alpha a^2$ and $r=\|d\|$. Each margin bound is then $\gamma-r^2/2=\alpha(1-\alpha)a^2>0$. The protected difference vanishes along the segment, and the persistent gain equals the positive comparator gain. The strict bounds persist with sufficiently small certified errors by reducing $\gamma$ to allow for the measured slope error. Other VCM states may admit no such direction.
\end{proof}

\subsection{When a protected response becomes obsolete}

A fall in viability in one context need not put every protected response in doubt. Under our VCM rule, the controller uses the CR trial apparatus and the AFM registry to test whether to reopen the affected direction while preserving unrelated records.

\begin{cor}[A change in a measured row]\label{loc:learning-main-4150}\label{learn:rows}
In a fixed context, take two prespecified batches satisfying
Theorem~\ref{learn:rank}'s entrywise noise bounds.
Assign each batch error level $\alpha$ and use a common entry
radius $\varepsilon$. Flag row $k$ when
$\|\widehat J'_{k\cdot}-\widehat J_{k\cdot}\|>\tau$,
where $\tau>2\sqrt d\,\varepsilon$. With probability at
least $1-2\alpha$ no unchanged row is flagged and every
change larger than $\tau+2\sqrt d\,\varepsilon$ is flagged.
\end{cor}
\begin{proof}\label{loc:learning-main-4160}
The row error in each batch is at most
$\sqrt d\,\varepsilon$ on joint coverage. Subtract the
two estimates and apply the reverse triangle inequality.
A change in the remaining band can go undetected.
For separately addressable flags, leave every other
context's flags untouched. If one release costs at most
$w_{\rm rel}$ and consumes at most $d_{\rm rel}$ of
each nonwork slack, the second batch and every possible
release pattern cost at most $nd(w_p+w_s)+m w_{\rm rel}$
and $ndd_p+m d_{\rm rel}$ respectively. Add fixed and
recomputation charges, including any interrupted branches
and restoration. A coupled projector must be recomputed
and certified against all retained constraints.

The confidence statement holds simultaneously for the prespecified batches. Selecting an old batch because its last reading
was large can destroy a conditional interpretation.
For example, let a sequence emit $+1$ or $-1$ with equal
probabilities until the first minus, then emit zeros.
Each mark is conditionally centred. Set $n=128$, $m=d=1$,
$b=0$, $\sigma=1$, $\alpha=1/4$. The second batch measures
the same zero mean without noise. The threshold $3/4$
exceeds twice the radius in \eqref{learn:noise}, since
$\log8<3$. If the last reading in the old batch is positive, all 128 readings must be positive, so the row is certain to be flagged conditional on this event. The unconditional probability of flagging the row is only $2^{-98}$.
Indeed, 97 initial positive readings followed by a negative one give an average of $96/128$, exactly the threshold, while 98
positives suffice whatever follows.
\end{proof}
A changed slope alone need not make a release beneficial.
We next measure the effect of removing the particular
constraint.

For each registered protected direction $j$, viability component
$k$, and observable context $z$, the incumbent constructs a
nonessential test copy that preserves the current protected
rule and a second nonessential copy with direction $j$
released. Both copies receive matched substrates paid for from the work reserve
while the incumbent continues its essential role. Their bounded, normalised assay marks linked to viability are
$Y^0_{j,k,z,r},Y^1_{j,k,z,r}\in[0,1]$ in pair $r$.
A paid internal random mark determines the pair order.
Let $D_r=Y^1_r-Y^0_r\in[-1,1]$.
Let $\beta_r\ge0$ be a bound on the discrepancy between the staged and installed responses
for this \emph{paired} effect, computed from both
arms by \eqref{d:vtag:7e}, with uncertainty in measured rates
and reachable law changes included. If the controller cannot certify an allowance within the operational release limit, it abstains from releasing the record.
The conservative
score $X_r=D_r-\beta_r$ tests whether releasing $j$
helps the actual continuation function in context $z$.
The controller adds this score only to the evidence for the selected context, direction and component.

\begin{thm}[Selective reopening with false-release control]\label{loc:learning-main-4217}\label{d:rV38}
Fix a protected record $j,k,z$ and let $\mathcal{F}_r$ be the
physical and learning history through paired assay $r$.
Under the null that releasing $j$ has no positive
post-promotion effect, suppose the valid physical transfer
allowance gives
$\Expect[D_r\mid\mathcal{F}_{r-1}]\le\beta_r$. Here the inequality holds almost surely, even if the allowance is determined only when the pair is scored. Each score is entered once. The means refer to the law of the scored pairs, including selection for completion. An attempt yielding no scored pair changes neither count nor wealth. Use $0<\alpha_j<1$ for each record or separately budgeted episode.
For any predeclared $\lambda>0$ define
\begin{equation}\label{d:vtag:25}
E_{j,n}(\lambda)=
\exp\left\{\lambda\sum_{r=1}^nX_r
-\frac{n\lambda^2}{2}\right\}.
\end{equation}
Then $E_{j,n}$ is a nonnegative supermartingale with
$E_{j,0}=1$, and the rule that reopens record $j$
only when $E_{j,n}\ge1/\alpha_j$ satisfies
\begin{equation}\label{d:vtag:26}
\Prob_{H_j}\{\text{ever falsely reopen }j\}
\le\alpha_j .
\end{equation}
For countably many records with
$\sum_j\alpha_j\le\alpha$, the probability of any
false reopening is at most $\alpha$.

For detection, start the test at unit wealth and suppose the conservative scores
obey $\Expect[X_r\mid\mathcal{F}_{r-1}]\ge\delta>0$ throughout the block, with
$0\le\beta_r\le\bar\beta$. Let $w>0$ bound the conditional range length of $X_r$.
One may always take $w=2+\bar\beta$. A fixed registered allowance or any allowance calculated from the history before the pair gives $w=2$.\par With
$\lambda=\delta/2$, after $n\ge8\log(1/\alpha_j)/\delta^2$ paid pairs, the probability
of completing all $n$ pairs without crossing is at most $B_n(w)=\exp\{-n\delta^2/(2w^2)\}$.
Thus the probability of reopening by then under the threshold rule is at least
the probability of completing the block minus $B_n(w)$. For $w=2$ this error is
$\exp(-n\delta^2/8)$. Reopening here means the statistical decision at the first
certified crossing. A subsequent physical veto or an unpaid erasure can still
prevent an actual release.\par The test can also operate without knowledge of $\delta$. For any fixed
$\tau>0$, mix \eqref{d:vtag:25} against the half-normal density
$\pi_\tau(\lambda)=\sqrt{2/\pi}\,\tau^{-1}
e^{-\lambda^2/(2\tau^2)}\mathbf1_{\{\lambda>0\}}$.
With $S_n=\sum_{r\le n}X_r$ and
$a_n=n+\tau^{-2}$, its exact value is
\begin{equation}\label{d:vtag:26a}
E^{\rm mix}_{j,n}
=\frac{2}{\tau\sqrt{a_n}}
\exp\!\left(\frac{S_n^2}{2a_n}\right)
\Phi_{\rm N}\!\left(\frac{S_n}{\sqrt{a_n}}\right),
\end{equation}
where $\Phi_{\rm N}$ is the standard normal distribution function.
This process has the same false-release bound \eqref{d:vtag:26}.
If the positive-drift premise holds, put
$\pi_\delta=\int_{\delta/4}^{\delta/2}
\pi_\tau(\lambda)\,d\lambda>0$.
For
\begin{equation}\label{d:vtag:26b}
n\ge \frac{32}{3\delta^2}
\left[\log(2/\alpha_j)+\log(1/\pi_\delta)\right],
\end{equation}
the probability of completing all $n$ pairs without the
mixture crossing is at most $B_n(w)$, again $\exp(-n\delta^2/8)$
for the registered test. A predeclared finite test
ceiling $N_{\max}$ at least as large as the right
side of \eqref{d:vtag:26b} suffices for this conclusion. Its
count and certified score enclosure fit a finite
declared memory capacity when the readout supplies
the required precision. Without that precision,
the ideal mixture bound remains valid but the
physical release transaction abstains.
Uniform detection with one fixed finite ceiling
requires a declared positive minimum effect.
No finite sample bound works uniformly for arbitrarily small $\delta>0$. The false-release guarantee does not
require that minimum effect.
\end{thm}
\begin{proof}\label{loc:learning-main-4290}
Write $m_r=\Expect[D_r\mid\mathcal{F}_{r-1}]$. The null gives the pointwise
comparison $X_r\le D_r-m_r$. Since $\lambda>0$, exponentiation
preserves this order. The conditional range of $D_r$ has length at
most two, so Hoeffding's lemma gives $\Expect[\exp(\lambda
X_r-\lambda^2/2)\mid\mathcal{F}_{r-1}]\le1$. This argument keeps the random allowance $\beta_r$ inside the expectation. On an attempt that supplies a score, the bound is conditional on scoring given the preceding history. On all other attempts the factor is one. Averaging over the two possibilities and multiplying proves the supermartingale property. Ville's maximal inequality gives \eqref{d:vtag:26}.
The countable union bound proves the assertion for several records.

Under the alternative, $-1-\bar\beta\le X_r\le1$. A shift determined by the past preserves the original range of length two. For any admissible $w$ and $t>0$, the conditional
expectation of $\exp\{t(\delta-X_r)-t^2w^2/8\}$ is at most one by the same lemma.
For an interrupted block, multiply by the indicator that the next pair is obtained.
Conditional on the preceding history the expected factor is at most the completion
probability when the premise holds for the completed-pair law. Equivalently, for a
prescribed block of potential pairs satisfying the premise, intersect the deviation
event with full completion. Neither argument conditions on future completion. Thus
iteration and Markov's inequality at $t=2\delta/w^2$ give $\Pr(\text{complete } n,\
S_n<n\delta/2)\le B_n(w)$. At $S_n\ge n\delta/2$, $\lambda=\delta/2$ gives $\log
E_{j,n}\ge n\delta^2/8$, which suffices to cross the threshold. An earlier crossing already counts as detection.
For the mixture, integrate the nonnegative
supermartingales against the fixed half-normal
probability law. Tonelli's theorem preserves the
supermartingale property and \eqref{d:vtag:26}. Completing the
square in the Gaussian integral gives \eqref{d:vtag:26a},
including $E^{\rm mix}_{j,0}=1$. On the event
$S_n\ge n\delta/2$, every
$\lambda\in[\delta/4,\delta/2]$ satisfies
$\lambda S_n-n\lambda^2/2\ge3n\delta^2/32$.
Hence
$E^{\rm mix}_{j,n}\ge
\pi_\delta e^{3n\delta^2/32}$,
and \eqref{d:vtag:26b} makes this at least $2/\alpha_j$.

The bound $B_n(w)$ again controls the
complementary event on complete blocks.
Within the declared finite test ceiling, store only
$(n,S_n)$. Evaluate \eqref{d:vtag:26a} to an outward-rounded
finite precision with certified lower bound at
least half its exact value. Release only when that
lower bound reaches $1/\alpha_j$, and charge the
calculation. This cannot increase false releases,
and the factor two in \eqref{d:vtag:26b} covers its precision
allowance on the stated detection event. If drift begins after an earlier history, condition on that history. For the fixed test, multiply the lower bound on wealth by its value at the change. For the mixture, replace $\pi_\delta$ by the integral of the pre-change wealth against $\pi_\tau$ on the same interval. Both statements follow by factoring the exponential for each $\lambda$. A deficit in the evidence accumulated before the change can delay a crossing. A fresh diagnostic episode pays the reset cost specified below.
One finite procedure uses rational bisection for each
square root. For $x\ge0$, bound
$\Phi_{\rm N}(x)=1/2+(2\pi)^{-1/2}
\int_0^x e^{-t^2/2}\,dt$
by upper and lower Riemann sums on a rational grid.

Monotonicity of the integrand makes their difference
at most one grid width times $(2\pi)^{-1/2}$.
Use $\Phi_{\rm N}(-x)=1-\Phi_{\rm N}(x)$ for $x<0$.
Bound each exponential by rational Taylor sums with
a geometric tail after the truncation order exceeds
its bounded argument. In the binary example below with a rational allowance, $S_n$ is rational and
bounded because $n\le N_{\max}$. Since \eqref{d:vtag:26a} is
strictly positive on that compact range,
refining these intervals reaches the required
relative factor two after finitely many charged
operations. For general bounded real marks, the
stored sufficient score must carry an outward
measurement interval narrow enough for the same
certificate. Otherwise the operational rule abstains.
Insufficient work also produces abstention.
For any fixed finite ceiling, choose a Bernoulli
pair family with effect $\delta$ tending to zero.
Its finite joint observation law converges in total
variation to the zero-effect law. The power of any
level-$\alpha_j$ release test is then at most
$\alpha_j+o(1)$ as $\delta\downarrow0$, proving the
stated absence of a uniform finite detection ceiling.\par To see why bounded allowances alone cannot give the exponent for $w=2$, consider the statistical premises with all pairs completed. Independently at each draw take $(D_r,\beta_r)=(1,0)$ with probability $.7$ and $(-1,1)$ otherwise. The first coordinate is a difference of binary marks. The stage and target laws can coincide. A tight enclosure in \eqref{d:vtag:7e} then gives zero. A conservative enclosure also allowing a disjoint initial state law for one arm gives one. Choose the tight enclosure after a positive mark and the wider one otherwise. Both contain the true laws. Now $X_r$ is $1$ or $-2$, with drift $\delta=.1$. For large $n$ divisible by $100$, set $\alpha_j=e^{-.0009n}$ and fix $\tau=1$. Both sample requirements hold since $.0009<3\delta^2/32<\delta^2/8$.\par Among sequences with exactly $.68n$ positive draws, at least a fraction $1/n$ have $S_k\le .04k$ for every $k\le n$. Indeed, rotate a sequence just after a maximum of $S_k-.04k$, whose final value is zero. Each rotated sequence has at most $n$ preimages. For these paths $\lambda S_k-k\lambda^2/2\le .04^2k/2\le .0008n$ for every $\lambda>0$. Neither test crosses. Under success probability $.68$ the specified count is a mode of the binomial distribution, with mass at least $1/(n+1)$. Changing back to $.7$ gives a noncrossing probability at least $\exp\{-n\KL(.68\Vert .7)\}/[n(n+1)]$, where $\KL$ denotes binary relative entropy. Its second derivative in the first argument is $1/[p(1-p)]\le1/.21$ on $[.68,.7]$, so $\KL(.68\Vert .7)\le .02^2/.42<.00125=\delta^2/8$. The lower bound therefore exceeds the error bound for a range of length two for large $n$. The fixed paired diagnostic in Lemma~\ref{d:rV39} never chooses its allowance this way.
\end{proof}

\begin{lem}[Using a paired viability test to reopen an AFM record]\label{loc:learning-main-4366}\label{d:rV39}
Suppose the paired protected assay has one fixed,
predeclared transfer allowance $\beta\in[0,1]$.
Before each pair, the incumbent's frozen record predicts
the intact setting and AFM's fixed shadow challenger
predicts the released setting. Route the joint physical
mark $O_r=(Y^0_r,Y^1_r)$ to that record, and define the
two bounded losses on this same observed mark by
$Y^{\rm rec}_r=1-Y^0_r$ and
$Y^{\rm chal}_r=1-Y^1_r$.
With AFM's hysteresis margin $\kappa_j=\beta$,
the reopening increment \citep{adaptAFM} is
\begin{equation}\label{d:vtag:26c}
Y^{\rm rec}_r-Y^{\rm chal}_r-\kappa_j
=Y^1_r-Y^0_r-\beta=X_r.
\end{equation}
With the same fixed half-normal mixing law and certified
sub-Gaussian scale one, AFM's outcome e-process
\citep{adaptAFM} is exactly \eqref{d:vtag:26a}.
Consequently, a single stream of paid observations can trigger both the VCM test for causal release and AFM's own rule for reopening a record, subject to its routing, grace-window and capacity checks. If the physical
transfer allowance varies by pair, this exact identity
does not follow from AFM's fixed-margin rule.
\end{lem}
\begin{proof}\label{loc:learning-main-4392}
The two loss functions are fixed before the outcomes arrive and are evaluated on the same pair. Substitution
gives \eqref{d:vtag:26c}. Conditional on the unchanged record's
physical null, the mean of this increment is at most
zero. Its range has length two. Therefore the AFM e-process and \eqref{d:vtag:26a} use the same increments,
variance proxy, and mixing measure. The remaining AFM operating conditions require separate verification.
\end{proof}

\begin{prop}[Why AFM importance alone cannot identify a harmful rule]\label{loc:learning-main-4403}\label{d:rV40}
Fix an AFM protected sensitivity row $B_j$ and available
projector $A$. Its AFM importance signal is
$\chi_j(g)=\min\{1,\|B_j A g\|^2/
(1+\|A g\|^2)\}$. If two physical contexts have the
same observable route and gradients $g$ and $-g$,
then each exponential moving average of AFM importance follows the same trajectory in both contexts when initialised identically. A release rule based only on those averages and the common route therefore cannot distinguish a context in which release improves viability from one in which it reduces viability.

The proposed VCM rule keeps the AFM importance averages and also stores signed evidence
for each record $j$ in context $z$. Let $s^{(k)}_{j,z,n}$ be its signed average on scale $k$ after $n$ pairs. For
$\rho_k=2^{-(k+1)}$ and a completed paid pair,
\begin{equation}\label{d:vtag:26d}
s^{(k)}_{j,z,n+1}
=(1-\rho_k)s^{(k)}_{j,z,n}+\rho_k X_{j,z,n+1},
\quad k=0,\ldots,K-1.
\end{equation}
The paired test priority may depend predictably on
these signed traces, but release requires the
time-uniform e-process crossing \eqref{d:vtag:26a}. Under the count ceiling in Theorem~\ref{d:rV38}, a finite
score alphabet gives only finitely many exact trace states.
Otherwise the controller can round the traces for predictable
priority and use a certified lower enclosure of the e-process
for release. It pays for all storage and updates and abstains
if precision or capacity fails. This separates importance from evidence
that a protected rule has become harmful.
\end{prop}
\begin{proof}\label{loc:learning-main-4426}
Both squared norms in $\chi_j$ are unchanged by
$g\mapsto-g$, so $\chi_j(g)=\chi_j(-g)$.
Induction on the AFM recurrence for the exponential moving average \citep{adaptAFM}
gives identical traces. With identical traces and the same route, a deterministic rule must make the same release decision even if the paired physical effects have opposite signs. For a concrete physical example,
let a one-shot repair success probability on a compact
parameter interval be $a+s_e b\theta$ with
$0<a\pm b\theta<1$ and $s_e\in\{-1,1\}$.
It is realised over duration $t>0$ by the positive
reaction rate $-t^{-1}\log(1-a-s_e b\theta)$.
Its two context gradients are $b$ and $-b$, while
the effect of a nonzero parameter change reverses
sign. The update
\eqref{d:vtag:26d} uses the signed difference after the transfer
allowance and does not change AFM's own importance
recurrence. Because its priority is chosen before the
next pair, adaptive assay selection preserves the
conditional supermartingale argument of \eqref{d:vtag:25}--\eqref{d:vtag:26a}.
The release decision still uses that e-process, so
the trace bank alone cannot create a false release.
\end{proof}

Reopening removes only the selected record's constraint from
the AFM protection registry. At that instant it changes no
material parameter or deployed output. Before a subsequent
physical update, AFM recomputes its available and protected
projectors, shield, sketch error and retention certificate for all
remaining records. The subsequent
physical update must pass the paid VCM gate \eqref{d:vtag:32f},
which compares survival bounds and checks every registered vital
margin floor. The componentwise gain estimate
\eqref{d:vtag:22}--\eqref{d:vtag:24} can additionally certify
strict improvement of each mean margin when its lower bounds
are positive.
Thus AFM's certificate continues to cover unrelated \emph{registered} behaviours. Extending it to unregistered routes to viability or to every reachable state requires separate proofs of coverage and physical transfer. All paired assays, record updates,
reopening, and shield recomputation debit \eqref{d:vtag:2}.

\subsection{Survival throughout the decision interval}

The expected viability vector \eqref{d:vtag:19} leaves open
the possibility of a failure earlier in the interval.
Let $\mathcal{K}$ be the finite set of states that retain the
operative constructor without crossing an absorbing damage
face. In the subgenerator $Q_u^{\mathcal{K}}$ of the full
paid process, keep the diagonal exit rates unchanged and
retain only off-diagonal entries with safe destinations.
Let $\nu_u$ be the full post-debit distribution for action $u$, including all sensing, inference, shield and actuation charges. Retain any loss before the dwell as failure mass in this law when comparing actions from a common earlier decision. Restrict to safe states without renormalising. An infeasible debit disables the action.

\begin{thm}[An action test based on the probability of survival]\label{loc:learning-main-4479}\label{d:rV41}
For any physically enabled fixed action $u$ and horizon
$H>0$, the probability of avoiding failure throughout
$[0,H]$ is exactly
\begin{equation}\label{d:vtag:27}
S_u(H;\nu_u)=
\nu_u^{\mathcal{K}} e^{H Q_u^{\mathcal{K}}}\mathbf1 .
\end{equation}
If paid observations supply a candidate posterior
$\widehat\nu_u$ and subgenerator
$\widehat Q_u^{\mathcal{K}}$ with simultaneous certified errors
$\|\nu_u-\widehat\nu_u\|_{\rm TV}\le\epsilon_{\nu,u}$
and
$\|Q_u^{\mathcal{K}}-\widehat Q_u^{\mathcal{K}}\|_{\infty\to\infty}
\le\epsilon_{Q,u}$, then
\begin{equation}\label{d:vtag:28}
|S_u-\widehat S_u|
\le\epsilon_{\nu,u}+H\epsilon_{Q,u}
=:\epsilon_u(H).
\end{equation}
For a baseline $u=0$ and proposed urgent action $u=1$,
the internally computed rule
\begin{equation}\label{d:vtag:29}
\widehat S_1-\epsilon_1(H)
>
\widehat S_0+\epsilon_0(H)
\end{equation}
therefore guarantees, on the joint calibration event, a strict increase in the probability that the same individual survives the entire interval. Each side uses its own
post-debit posterior and generator, so \eqref{d:vtag:29} includes
the urgent action's work and physical side effects.
For a deterministic latency $\tau\ge0$, let $t_0=\min\{\tau,H\}$
and $t_1=(H-\tau)_+$. When activation changes only the generator,
replace the semigroup in \eqref{d:vtag:27} and the generator
error term in \eqref{d:vtag:28}, respectively, by
\[
 e^{t_0 Q_{\rm pre}^{\mathcal K}} e^{t_1 Q_{\rm post}^{\mathcal K}},
 \qquad t_0\epsilon_{Q,\rm pre}+t_1\epsilon_{Q,\rm post}.
\]
For $\tau\ge H$ the pre-action law alone runs for $H$.
If activation itself makes a state transition, include its
kernel and any associated error at the actual activation time
when that time belongs to the observation window.
An uninformative interval $[0,1]$ cannot pass this test.
\end{thm}
\begin{proof}\label{loc:learning-main-4520}
For a finite killed continuous-time Markov chain,
$e^{H Q_u^{\mathcal{K}}}$ gives the transition probabilities
among safe states with all paths that exited $\mathcal{K}$
discarded. Summing its row over safe endpoints proves
\eqref{d:vtag:27}. Add and subtract
$\widehat\nu_u^{\mathcal{K}}e^{H Q_u^{\mathcal{K}}}\mathbf1$.
The first difference is at most
$\epsilon_{\nu,u}$ because the result vector lies in
$[0,1]^{|\mathcal{K}|}$. Duhamel's identity and the fact
that each killed semigroup has operator norm at most one in the sup norm bound the second difference by
$H\epsilon_{Q,u}$. This proves \eqref{d:vtag:28}.
For two phases, insert the product of the estimated first kernel
and the true second kernel and apply the same bound to each
difference. Both durations are nonnegative, so each unchanged
factor is a contraction. Applying the lower bound to action 1
and the upper bound to action 0 proves \eqref{d:vtag:29}.
\end{proof}

\begin{prop}[From calibration to continued operation]\label{loc:learning-main-4537}\label{learn:lift}
Write $R_t(x,a)$ for the conditional probability of an
exit before the next operation ends, starting in state $x$
and taking action $a$. Include the paid controller state.
Suppose the old prediction $\widehat R_t$ has uniform
absolute error at most $\epsilon_t$ on the reachable
interface, the deployed prediction changes by at most
$b_t$ and the physical risk changes by at most $d_t$.
Include all changes of routing and residual outputs in
$b_t$. Require a single funded, observable choice, possibly
inaction, with
\[
 \widehat R_{t+1}(x,a)+\epsilon_t+b_t+d_t\le\alpha_{t+1}
\]
at every state compatible with its reading. On histories
where these certificates hold, the next conditional risk
is bounded by $\alpha_{t+1}$. If these conditional bounds
hold throughout, with deterministic $\alpha_i\in[0,1]$,
the probability of remaining in the safe set from a certified initial state satisfies
\[
 \PP(\text{no exit})\ge\inf_n\prod_{i=1}^n(1-\alpha_i)
 \ge\max\left(0,1-\sum_{i\ge1}\alpha_i\right).
\]
\end{prop}
\begin{proof}\label{loc:learning-main-4562}
The triangle inequality bounds the new prediction error
by the three stated allowances. Averaging over the compatible
states and any randomised choices preserves the bound for
the actual conditional law. The need for a common observable
decision follows already from two indistinguishable states
with disjoint safe action sets. An admissible choice for
each state separately may be unavailable to the controller.

Write $H_i$ for survival through operation $i$. Conditional
expectation gives $\PP(H_{i+1})\ge(1-\alpha_{i+1})\PP(H_i)$.
Iterate and take the decreasing limit. For each finite $n$, $1-\prod_{i=1}^n(1-\alpha_i)=\sum_{i=1}^n\alpha_i\prod_{j<i}(1-\alpha_j)\le\sum_{i=1}^n\alpha_i$. Nonnegativity of the product gives the second bound. With predictable
allowances the additive charge is instead
$\sum_i\E[\one_{H_i}\alpha_{i+1}]$. If calibration holds only
on a simultaneous confidence event, stop at its first
failure of certification and charge the probability of
failure separately. Conditioning on future successful
certification could alter the transition law.

At zero risk, a positive transition from a reachable atom
of positive mass leads to another reachable atom. This
gives closure on the reachable certified states of the
finite process. To infer closure from every point of the
safe set, check the transition there as well. A loose
positive upper bound does not imply failure. With
continuous states, full mass on an open interval need
not exclude its endpoints from the support. A closed
full-mass set contains the support. Conversely, independent trials with any fixed positive failure probability have
zero chance of perpetual survival.
\end{proof}

Charge the full running cost of sensing, updating, shielding and selecting an action. A uniform upper bound on this cost suffices if every prefix guard, capped receipt and simultaneous renewal bound remains valid at that cost.
Indeed, subtraction preserves the lower stock comparison
and taking a common cap after adding a guaranteed receipt
preserves it again. Apply these two steps successively,
starting from the actual funded state. If a larger stock changes the observations or eligibility for a receipt,
the same comparison needs a law valid at the resulting
state. If the gate on an internal module's output is zero, resetting that module leaves the immediate output unchanged. It provides no missing work,
repair or future evidence of usefulness. The persistent
gain in \eqref{d:vtag:23} applies separately to accepted
learning transactions.

\begin{prop}[When it pays to intervene before failure]\label{loc:learning-main-4612}\label{d:rV42}
Consider a damage stock $d$ and failure threshold $D$ in
integer units, with $m=D-d\ge2$
units remaining before failure. During this interval there is no repair or competing cause of failure. Without control, unit
damage events form a Poisson process of rate $\lambda>0$.
After a paid control and inference
latency $0\le\tau<H$, a physically actuated shield lowers
the rate to $\lambda'\in[0,\lambda)$, with independent
Poisson increments at this new rate.
The control requires $C_{\rm ctrl}>0$ units of work and is enabled
only when the post-debit reserve supports every required
reaction over the horizon. Protected coupons of the same
material are exposed for declared times with the shield
off and on. Their event counts provide paid Poisson
confidence intervals
$[\lambda_L,\lambda_U]$ and
$[\lambda'_L,\lambda'_U]$ by the tail inversion in the
rate-calibration Lemma~\ref{d:rV9}.

Measure the remaining stock in units of damage that can still
be absorbed up to failure and set it to zero on failure.
Without control, its expectation at horizon $H$ and its signed
expected change in the same units are
\begin{equation}\label{d:vtag:30}
M_H(\lambda)=
\sum_{n=0}^{m-1}(m-n)
e^{-\lambda H}\frac{(\lambda H)^n}{n!},
\qquad
\Delta d_H=M_H(\lambda)-m<0 .
\end{equation}
For any declared urgency boundary $b\in(0,m)$ in stock units, there is
an open set of finite rates with $M_H(\lambda)<b$ while
the current margin is still $m>0$. On that set, the
forecast can trigger control before physical collapse.
The exact baseline and controlled horizon survival laws
are
\begin{equation}\label{d:vtag:31}
\begin{split}
S_0&=\Prob\{\operatorname{Pois}(\lambda H)<m\},\\
S_1&=\Prob\{\operatorname{Pois}(
  \lambda\tau+\lambda'(H-\tau))<m\}.
\end{split}
\end{equation}
Consequently $S_1>S_0$. An entirely observation-based
sufficient gate is
\begin{equation}\label{d:vtag:32}
\lambda_U\tau+\lambda'_U(H-\tau)
<\lambda_L H .
\end{equation}
On joint coverage, \eqref{d:vtag:32} certifies the strict
survival advantage from the comparison state. Including the costs and hazards of acquisition, let $A$ denote completion
of both coupon exposures and readings. For any prescribed
$0<a<1$, sufficiently large deterministic exposure followed
by sufficiently large finite count capacity gives probability
at least $[\PP(A)-4a]_+$ of completing with both rates covered
and the strict gate satisfied. This assumes the completed
counts agree with the potential Poisson counts up to
overflow.
\end{prop}
\begin{proof}\label{loc:learning-main-4667}
The stopped damage stock is
$\min\{d+N_H,D\}$, where $N_H$ is a rate-$\lambda$
Poisson count. Its remaining margin is
$(m-N_H)_+$, whose expectation is \eqref{d:vtag:30}.
As $\lambda H$ grows, \eqref{d:vtag:30} tends to zero
continuously, so a finite-rate open set crosses any
$b\in(0,m)$ before the present state has failed.
Before shield activation, damage has mean
$\lambda\tau$. Afterwards the additional damage has mean
$\lambda'(H-\tau)$. Independent Poisson increments
sum to a Poisson count with the combined mean in \eqref{d:vtag:31}. For $m\ge1$ the Poisson
lower-tail probability
$e^{-\mu}\sum_{n=0}^{m-1}\mu^n/n!$ has derivative
$-e^{-\mu}\mu^{m-1}/(m-1)!<0$ for $\mu>0$.
Since $\lambda\tau+\lambda'(H-\tau)<\lambda H$,
strict improvement follows. Replacing the controlled
mean by its confidence upper bound and baseline mean
by its confidence lower bound proves \eqref{d:vtag:32}.
To see the finite observation claim, take a fixed coupon
exposure $t$ in each setting. The coupon must count primitive
damage arrivals during that exposure. A counter stopped at
the target's damage threshold need not have this Poisson law.
For an observed count $k$ and any rate $z$ retained by
two-sided tail inversion at level $a$,
\[
 |k/t-z|\le\sqrt{2z/(at)}.
\]
Indeed, if $k$ lies strictly on either side of $zt$, the
corresponding tail has probability at least $a/2$ and
Chebyshev's inequality gives this bound, also valid at
equality. On the coverage event, apply it to the true rate $z_0$ and
to any retained $z$. Adding the bounds and cancelling
$\sqrt z+\sqrt{z_0}$ when nonzero gives
$|\sqrt z-\sqrt{z_0}|\le\sqrt{2/(at)}$. Both intervals
therefore shrink uniformly over their covered outcomes,
including the case of zero rate. Since the true gap in
\eqref{d:vtag:32} is $(\lambda-\lambda')(H-\tau)>0$,
sufficiently large finite $t$ forces the strict test on
joint coverage.

Next, store $\min(k,N)$ and abstain at $N$. Choose $N$
after $t$ so each overflow tail is below $a$. The probability of a miss or an overflow in either arm is at most
$4a$. Intersecting with $A$ gives the asserted lower
bound without any independence of $A$ and the counts.
For $\PP(A)>0$ the corresponding conditional error is
at most $\min(1,4a/\PP(A))$. The difference can be substantial. If completion occurs only at zero counts for a
positive rate with $e^{-z_0t}<a/2$, the completed reading
always excludes the true rate. A fixed full schedule with
sufficient work and independent foreground hazard avoids
that selection. All its coupons, counter operations and
the shield debit must still be funded.
\end{proof}

If the genuine no-protection comparator emits the
selected actuator setting at a registered cue and all
of AFM's capacity, consistency, support, retention,
and endpoint checks pass, the deployed residual shield
reproduces that setting exactly at the registered cue
\citep{adaptAFM}. In this example, the physical actuator map then selects the damage channel
with rate $\lambda'$. The paid physical and learning process
supplies the desired comparator output and the map from actuator
settings to hazard rates. The AFM guarantee establishes neither
of these. Its finite
guard does not extend to unregistered contexts.
Section~\ref{d:V:sec:joint-interfaces} specifies the separate interventions and costs for the ports of the catalytic compartment and the exchange pair.

\subsection{Which signals predict danger?}

A surprising signal may say little about the next failure, while a common reading may warn of an impending loss. In this finite example the controller compares the frequency of damage after each signal value to decide where to spend its sensing budget. No external task labels are supplied.

Let one of $J$ raw binary sensor streams be a cue $C$
with $\Prob(C=1)=1-\epsilon_C$, where
$0<\epsilon_C\ll1$. Conditional on $C=x$,
damage coupons experience a Poisson rate $\lambda_x$,
with $0<\lambda_0<\lambda_1$. The other $J-1$
streams are independent fair bits, independent of
$C$, physical damage, and all available actuator
effects. No raw stream is labelled as essential or
as a task identifier. A paid protected coupon exposed for
time $t_c>0$ returns the physical indicator
$Y=\mathbf1_{\{\text{at least one damaging event}\}}$.
Consequently
\begin{equation}\label{d:vtag:32a}
\mu_{C,x}=1-e^{-\lambda_x t_c},\qquad
\Delta_C=\mu_{C,1}-\mu_{C,0}>0,
\end{equation}
whereas every independent noise bit $N_j$ has
$\mu_{N_j,1}=\mu_{N_j,0}$ and
$\Delta_{N_j}=0$.

\begin{thm}[Choosing which unlabelled signal to measure]\label{loc:learning-main-4762}\label{d:rV43}
For each raw stream $j$ and bit value $x$, let an
incumbent obtain $n$ completed protected coupon marks,
paying construction, exposure, sensing, storage,
and work costs. Within a stable regime, assume
the potential marks for each cell are conditionally
independent Bernoulli variables with their physical
means. Take $n\ge1$ and $0<\eta<1$. Let
\begin{equation}\label{d:vtag:32b}
r_n=\sqrt{\frac{\log(4J/\eta)}{2n}},
\qquad
\widehat\Delta_j=
\left|\widehat\mu_{j,1}-\widehat\mu_{j,0}\right|.
\end{equation}
If $\Delta_C>4r_n$, then with probability
at least $1-\eta$ over the pre-sampled potential
coupon sequences, every completed full calibration
identifies $C$ as the unique stream with positive
lower confidence bound
$\widehat\Delta_j-2r_n>0$.
If the exact probability of completing and funding
all required coupon records before physical failure
and a declared deadline is $S_{\rm cue}$, the
unconditional correct-identification probability
is at least $[S_{\rm cue}-\eta]_+$.

The remaining-stock forecast \eqref{d:vtag:30} can be conditioned
on the identified cue. For a threshold $b\in(0,m)$ in stock
units choose $\lambda_0$ and
$\lambda_1$ so
$M_H(\lambda_1)<b<M_H(\lambda_0)$.
Then a paid urgency gate based on this forecast
responds to the common cue $C=1$ before collapse, while
the independent fair noise bits cannot change
its physical action value or urgency decision.
The fair bits have one bit of surprisal on every
observation, while the common threat cue has
surprisal $-\log_2(1-\epsilon_C)$, which can be
arbitrarily small. In this family, the controller's ranking tracks the physical effects on continued operation. Even a signal with very low surprisal can rank first.
\end{thm}
\begin{proof}\label{loc:learning-main-4803}
For the first $n$ potential marks in any one of the $2J$
sensor-value cells, Hoeffding's inequality gives
$\Prob(|\widehat\mu-\mu|>r_n)\le 2e^{-2nr_n^2}=\eta/(2J)$.
Let $G$ denote simultaneous coverage of all these fixed-size
means. The union bound gives $\Prob(G)\ge1-\eta$. On $G$,
$|\widehat\Delta_j-|\mu_{j,1}-\mu_{j,0}||
\le2r_n$. The signal's lower bound is
at least $\Delta_C-4r_n>0$. Every
independent noise bit's lower bound is at
most zero. Let $A$ be the event of funded completion of all
cells by the deadline. On $A$ the recorded means equal the
respective potential $n$-mark means. Hence $A\cap G$ entails
correct identification and has probability at least
$[\Prob(A)-\eta]_+=[S_{\rm cue}-\eta]_+$. This argument assigns
no fixed-$n$ radius to a shorter prefix stopped by the data.

The mean of the binary damage indicator \eqref{d:vtag:32a} follows from the
zero-event probability. Independence makes
the conditional physical continuation law,
including any fixed actuator's effect,
identical for $N_j=0$ and $N_j=1$.
Thus the response contrast between the two noise values is zero,
as is the sensitivity of viability at a fixed action to any parameter
that changes only the noise-emission law. A policy that changes actions on a noise bit can change the outcome through its own choice.
The function $M_H(\lambda)$ in \eqref{d:vtag:30} is
continuous and strictly decreasing from
$m$ to zero as $\lambda$ increases, so the
displayed rates can be chosen from a
nonempty open set. The urgency comparison uses these exact conditional forecasts. The coupon bound identifies the stream. The observation-based
action gate \eqref{d:vtag:32} then increases the probability of surviving the entire
interval on joint coverage when its calibrated inequality holds. The comparison of surprisal follows directly from the two bit probabilities.
\end{proof}

The rule identifies the informative sensor under the stated assumptions on damage coupons and the finite sensor set. It gives no general guarantee of identifying every vital coordinate. If a high-surprise
stream is correlated with damage, the same rule may
correctly prioritise it. In Theorem~\ref{d:rV43},
VCM distinguishes the cue from noise by comparing
measured damage frequencies. Incompressibility alone
cannot establish a causal link to viability.
Section~\ref{d:V:sec:intervention} applies the paid registry and the allocation test in both physical systems.

\section{Allocating evidence and accepting an update}\label{d:block:8}
When a forecast warns of a loss of service, the controller must decide which signal reflects a real physical constraint, whether more evidence is worth buying and whether it can afford the proposed intervention. We specify the observations available before each decision. In particular, evidence obtained by executing an action cannot justify the earlier choice to execute it.

\subsection{Measuring the physical effect of an update}

We now specify a VCM update rule for \eqref{d:vtag:1} with finite memory, sample size and work budget. A record qualifies for protection only if measurements show that the candidate affects continuation. The controller then compares the actions it can afford after paying for those measurements.

At state $x$ let $w$ be the number of work packets left in a store of capacity $W$, $c$ the active constructor and $d_i$ the damage in component $i$ with failure threshold $D_i$. We use the normalised coordinates
\begin{equation}\label{d:vtag:32c}
\mathbf v(x)=\left(
\frac{w+1}{W+2},\ 
\mathbf1_{\{c\ne\varnothing\}},\ 
\frac{D_1-d_1}{D_1},\ldots,
\frac{D_m-d_m}{D_m}\right)
\end{equation}
on nonabsorbed states and set every coordinate to
$-1$ on $\dagger$. These coordinates lie in the
bounded open region $(0,2)^{m+2}$ while the individual
is operative. The generic margin count in \eqref{d:vtag:19} is
$m+2$ for this implementation. Collapse occurs when the constructor indicator or a damage margin reaches zero. The upper faces of the region do not represent collapse.
Even at the lowest allowed work level, the system may still be able to take in fuel. Let
$d_{\rm col}(x)=\min\{v_c(x),v_{d_1}(x),\ldots,
v_{d_m}(x)\}$, the normalised distance to the
declared lower collapse faces in the sup norm.
Set $d_{\rm col}(\dagger)=-1$ by the same signed convention.
The expected change in this dimensionless score over $H$
measures \emph{functional} valence. For example, in the single-stock
model of Proposition~\ref{d:rV42}, without control,
\[
 \E[d_{\rm col}(X_H)]=M_H(\lambda)/D-(1-S_0).
\]
The surviving contribution is the expected remaining stock
divided by $D$. The contribution of failure is the negative of its probability.
An urgency threshold for this score is dimensionless, whereas
$b$ in the stock forecast counts damage units.
Functional valence makes no claim about subjective experience.

The current coordinates in \eqref{d:vtag:32c} must be measured by the system.
The guarded readout and prepaid
finite-capacity event monitor specified
after \eqref{d:vtag:1} incur positive costs in sensing, memory and time. The readout supplies the discrete work, constructor and damage registers only if the individual survives until it finishes. The readout consumes work, so the subsequent counted fuel jumps replenish the store to $W$ while the paid
monitor tracks any intervening changes.
The controller abstains on overflow or timeout. When refill completes, it decides at the last observed fuel input, before any unmonitored waiting time. Constructor loss is absorbing. In the example below the controller requires the measured coordinates
$(w=W,c\ne\varnothing,d_1=d_2=1)$
at this point. It reaches them with positive probability and pays for the observation. A renewed return also requires the specified apparatus and record checks.

For a noisy or incomplete readout, the
posterior set $\mathcal N_t$ retains
every current coordinate still possible.
The rule evaluates the shortfalls and weights used in \eqref{d:vtag:32e} over that entire set
and invokes AFM only when one stored
weight vector and its required strict
sign certificates hold uniformly.
Otherwise it retains the uncertainty bounds and uses the no-op fallback. In
particular, $\mathbf v(x)$ enters the weights for \eqref{d:vtag:32e}
only after this paid readout and
monitored refill, and $F_0$ is
computed from that same observed
post-refill starting state.

At decision epoch $t$, the VCM state includes a bounded table of sensor and coupon observations. It stores a posterior set $\mathcal N_t$ for hidden regimes and unobserved physical coordinates, and a confidence set $\mathcal Q_t$ for the physical kernels, including switching and observation kernels when these are uncertain. The remaining state consists of AFM's registry of protected records and its sketch, a finite predictor, a finite table of signed VCM traces \eqref{d:vtag:26d} indexed by active record and observable context, and a finite pool of free memory slots. Every stored item
uses a slot. The controller stores rate and posterior sets as finite collections of rational intervals rounded outwards.
When hidden rates and mode beliefs are correlated,
the rule stores a coupled enclosure
$\mathcal P_t\subseteq\mathcal N_t\times\mathcal Q_t$
or a declared product of sets that contains it.

Paid marked
observations update this enclosure by \eqref{d:vtag:17n},
including survival selection, before new action
values are evaluated. If a positive likelihood
denominator or a bounded enclosure cannot be
certified, use the full physically allowed set.
When no enclosure fits the available capacity, the
rule uses the full declared rate range or simplex.
Exact Poisson-tail inversion for directly observed, paid counts from stationary channels, the anytime assay intervals \eqref{d:vtag:6},
bounded-mark rate inversion as in \eqref{d:vtag:17ip},
and the drift allowances \eqref{d:vtag:16}--\eqref{d:vtag:17} construct
$\mathcal Q_t$ where their stated sampling laws apply.
Hidden or unmeasured rates retain their full
declared physical range. If no justified posterior
is available, $\mathcal N_t$ is the entire simplex.

For a predeclared observable combination of mark and action,
paid protected aliquots may also supply a direct
bounded-mark interval for its conditional continuation
probability. When a uniform stage-to-operation
transfer allowance $\beta_b$ covers the complete
evaluation and action debits, widen the mark interval
by $\beta_b$ and intersect it with the generator-derived
interval for $S_b$. Exact equality is the case
$\beta_b=0$. Without that transfer certificate, retain
the generator interval alone. This method estimates the observable action value without identifying the rates specific to each hidden regime.
Thus the rule never inserts the true hidden regime,
rate, or future outcome into its state.
If the environmental law can change, the absence of an alarm does not establish that the old law still holds.

For an
unspecified or adversarial switch schedule, let
$\mathfrak Q_t^{\rm reach}$ be a predeclared physical
enclosure of every admissible generator \emph{path},
including allowed switch times during the next
horizon. Compute robust gate intervals over those
paths using their killed propagators until a certified dwell time or an exhausted switch budget rules them out. For a stochastic finite-state Markov family
with a certified transition-law set, instead use
the joint killed generator and paid posterior update
\eqref{d:vtag:17l}--\eqref{d:vtag:17o}. The calculation averages survival over the physical
switching law, while uncertainty in that law is
enclosed by the rate set. An unbounded switching
family with no computable outer bound forces the
interval $[0,1]$. If the reachable enclosure is
the full rate box, the gate may abstain. A narrow interval from an obsolete calibration cannot certify a physical advantage.

For a protected behavioural candidate $r$ in context
$z$ and registered physical endpoint $k$, the
incumbent pays for paired samples with the target mechanism intact in one sample and disabled in the other. For a terminal margin, normalise
$v_k\in[-1,1]$ to
$Y_k=(v_k+1)/2\in[0,1]$.
For the global-continuation endpoint use the
prepaid event-monitor mark
$Y_{\rm surv}=\mathbf1_{\{\tau_\dagger>H\}}$.
Even when the constructor coordinate is available, the rule uses the monitored event itself.
Form the paired score
$D_{r,j}=Y^1_{r,j}-Y^0_{r,j}\in[-1,1]$. For admission, arm 1 is intact and arm 0 is ablated. For release, the comparison above subtracts the intact response from the released response.
Let $\beta_{r,j}$ be its physically
justified stage-to-operation allowance
\emph{for the paired difference} in
these normalised units. If separate
signed-margin transfer bounds are used,
halve each arm's allowance and add the two results, as in \eqref{d:vtag:7e}. The allowance also
covers any reachable hidden law change
between the previously observed pair and its
registered target-ready law. An
unbounded transfer is assigned the
safe cap $\beta_{r,j}=2$, which cannot
produce a positive admission bound.
At each admission decision the controller
widens every retained pair's allowance
to the current reachable-law bound \eqref{d:vtag:7e},
charging any interval recomputation and
its separately allocated enclosure error.
The absence of an alarm alone does not justify reusing an allowance from before the switch.

This keeps the range, concentration
radius, and AFM bounded losses in \eqref{d:vtag:26c}
on one scale. For a pool of $R$ records fixed in advance, allocate error probability $\eta_A$ to admission. Let $\bar D_{r,n}$ be the mean paired difference in the first $n$ tests of record $r$ and $\beta_{r,j}$ the transfer allowance for its $j$th pair. Subtracting both the sampling radius $a_{r,n}$ and the mean allowance gives the lower bound $L_{r,n}$, where
\begin{equation}\label{d:vtag:32d}
a_{r,n}=\sqrt{\frac{2\log(2R n(n+1)/\eta_A)}{n}},
\qquad
L_{r,n}=\bar D_{r,n}-a_{r,n}
-\frac1n\sum_{j=1}^n\beta_{r,j}.
\end{equation}
Admit $r$ only if $L_{r,n}>0$,
AFM's separate frozen-candidate
validation passes on later paid
outcomes, a memory slot and AFM
protection capacity are available,
and the physical cost of the AFM
record write is paid. Set aside $\eta_A$ for the physical screen and a separate allowance for AFM validation before observing the data.
The admitted behaviour map is the measured physical
continuation component $F_{z,k}$ for a
margin endpoint, or
$\Phi_{r,z}=2\Prob(\tau_\dagger>H\mid
\mathrm{intact}\ r,z)-1$ for the
global-survival endpoint, at its
registered context. Multiply any uncertainty bound on a normalised mark mean by two to express it in signed-endpoint units. Its Jacobian row enters
AFM only through the paid estimator
\eqref{d:vtag:21a}--\eqref{d:vtag:21d} applied to that
registered bounded endpoint.

For release, choose a fixed
certified allowance $\bar\beta_j\in[0,1]$ that
dominates every pair's transfer allowance in the
episode. Use $X_r=D_r-\bar\beta_j$ in \eqref{d:vtag:26a},
and route the same joint outcome through AFM's
outcome mapping \eqref{d:vtag:26c}. The first diagnostic episode for a new record continues the AFM process. For records that persist across cycles, we propose a VCM rule that starts a fresh episode using the same increment formula. We prove the guarantee for this rule separately from AFM's continuation result. If no such bound, frozen
shadow challenger, or AFM routing certificate
is available, abstain from releasing the record.
The controller releases a record only after the applicable e-process crosses its threshold, the diagnostic grace and capacity conditions are met and the controller has paid to erase the record. AFM then
recomputes its projectors and retention checks.

\phantomsection\label{d:release:eligibility}An active record in a given context is eligible for a
release-assay episode only after a registered
productive stage mark in that cell or a certified
threat lower bound $u_{j,z}$ above its predeclared
threshold. Each episode has a finite assay ceiling
$N_{\max}$ from \eqref{d:vtag:26b}. With no eligible cell,
no release assay runs. At each eligible epoch, attempt one pair for the next eligible active record in round-robin order, using that record's context.
If the reserve permits a second pair and an eligible cell remains, give it to the
lexicographically first eligible maximiser of the predictable
score
$P_{j,z}=u_{j,z}+\max_k[s^{(k)}_{j,z}]_+$,
where $u_{j,z}=[1-\overline S_{0,j,z}(H)]_+$
is the certified lower bound on baseline failure
probability from that cell's paid forecast.
The trace score determines only which assay to run next. The evidence threshold,
AFM checks, and work guard control release.
Reserve the necessary slots and the positive work and memory-access debit before attempting a pair. Otherwise skip that attempt. Update the bounded score, $K$ traces and e-process count on completion. Every interrupted attempt incurs its executed costs and supplies no release evidence.

\noindent\textit{Choosing records without sensor labels.}
The controller need not know which sensor matters before testing begins. Given a finite observation alphabet $\mathcal Z$, a finite
guarded action alphabet $\mathcal U$, and registered
history length $L$, enumerate the
pool
\begin{equation}\label{d:vtag:32dp}
\mathcal R_L=\{r:\mathcal Z^L\longrightarrow\mathcal U\},
\qquad R=|\mathcal U|^{|\mathcal Z|^L}.
\end{equation}
The ordering uses raw symbols only. An invalid or
unaffordable action is rejected by its physical
guard, not reassigned a successful outcome.
A common bit encoding and padding convention, fixed before examining either system, allows the same enumeration rule on both finite interfaces. The large pool size $R$ entails substantial storage and assay costs. The enumeration need not be efficient.

\begin{thm}[Testing the contribution of a program without sensor labels]\label{loc:learning-main-5119}\label{d:rV44}
Fix one registered observable cell and future
challenge horizon. For each physically assayable
$r\in\mathcal R_L$, let
\[
\Delta_r=
\Prob_{\rm target}(\tau_\dagger>H\mid
{\rm intact}\ r)
-\Prob_{\rm target}(\tau_\dagger>H\mid
{\rm ablated}\ r)
\]
compare the complete target continuation laws from
the same prepared starting state, with each
branch's actual work and latency included.
A protected pair produces
$D_{r,j}=Y^1_{{\rm surv},r,j}
-Y^0_{{\rm surv},r,j}\in[-1,1]$,
where $Y_{\rm surv}=
\mathbf1_{\{\tau_\dagger>H\}}$ is
the prepaid absorbing-survival mark,
not a task reward or a designated raw sensor.
For the $j$th completed pair, denote the mean conditional on the paid history before the pair and on completion by $\mu_{r,j}$.
Evaluate $\Delta_r$ under the fixed
registered target-ready law for this cell.
Suppose a physically justified, predictable
transfer and drift bound
$|\mu_{r,j}-\Delta_r|\le\beta_{r,j}$
holds for all pairs retained in this cell.
The bound includes the effects of conditioning on completion and on the cell. Failed attempts yield no free
sample. Then the lower bound \eqref{d:vtag:32d}, with
$R=|\mathcal R_L|$ and
$\bar\beta_{r,n}=n^{-1}\sum_{j\le n}\beta_{r,j}$,
has, simultaneously for every adaptively selected
$r$ and attained completed count $n$, coverage
\begin{equation}\label{d:vtag:32dpp}
\Prob\{\forall r,\ 1\le n\le N_r:\quad
\bar D_{r,n}-a_{r,n}-\bar\beta_{r,n}
\le\Delta_r\le
\bar D_{r,n}+a_{r,n}+\bar\beta_{r,n}\}
\ge1-\eta_A.
\end{equation}
Here $N_r$ is the total number of completed
pairs for $r$ before physical failure or the
declared terminal horizon. It may be zero.
On this event no program with $\Delta_r\le0$
passes the VCM positivity screen. If a
program has $\Delta_r\ge\delta>0$ and some
completed count satisfies
$2a_{r,n}+2\bar\beta_{r,n}<\delta$,
it passes that screen. Its actual AFM record
is committed only after the separate AFM validation, capacity, and paid-write checks
in \eqref{d:vtag:32d}. The candidate protected behaviour is
the physical conditional-mean map
$\Phi_{r,z}(\theta)=
2\Prob_\theta(\tau_\dagger>H\mid
\mathrm{intact}\ r,z)-1$.
The raw program, context cell, and input
encoding are frozen with that record.
If this physical map lacks the differentiability required by AFM or a certifiable
nonzero row, no AFM admission follows.

Its row enters AFM's sketch only through
the paid intervention estimator
\eqref{d:vtag:21a}--\eqref{d:vtag:21d}, with its transfer error.
The full four-margin learning loss remains
\eqref{d:vtag:32e}. The screen leaves this loss unchanged.
The test needs an absorbing boundary for physical failure. It requires no task identifier, prior indication of which channel is vital or labels on the readout ports.
\end{thm}
\begin{proof}\label{loc:learning-main-5190}
For one fixed stream $r$, let $K$ indicate a scored pair at this attempt and write $D$ for its value, assigning zero to an incomplete pair. Given the paid past $\mathcal H$, centre at $m=\mathbb E[D\mid\mathcal H,K=1]$, with arbitrary $m$ if completion is impossible. On completion, convexity bounds the centred exponential moment by that for a sign with the same mean. Its centred log moment has second derivative at most one, with zero value and slope at the origin. On failure the exponential factor is one. Hence
\[
  \mathbb E[\exp\{\lambda K(D-m)-\lambda^2 K/2\}\mid\mathcal H]\le1 .
\]
This choice of centre matters. Keeping only positive signs from fair trials gives mean one among completed trials, even with zero initial mean.
Consequently
$\exp\{\lambda\sum_{j\le N_t}
(D_{r,j}-\mu_{r,j})-\lambda^2N_t/2\}$
is a nonnegative supermartingale in
attempt time, where $N_t$ is the number
of completed pairs. Stopping at the first
time $N_t=n$ gives, for fixed $n$,
\[
\Prob\!\left\{
\left|\bar D_{r,n}
-n^{-1}\sum_{j\le n}\mu_{r,j}\right|
>a_{r,n}\right\}
\le 2e^{-na_{r,n}^2/2}
=\frac{\eta_A}{R\,n(n+1)}.
\]
The event in this display includes reaching $n$ completions. The bound involves no division by the probability of surviving to $n$, and failed attempts supply no successful marks. Sum over every $r$ and $n\ge1$, using
$\sum_{n\ge1}[n(n+1)]^{-1}=1$.
The simultaneous event persists through
adaptive scheduling and stopping because
the bound was taken at every completed count.
The triangle inequality and the stated
physical transfer bound give \eqref{d:vtag:32dpp}.
If $\Delta_r\le0$, its lower bound is
nonpositive. Conversely, on the same event,
$\bar D_{r,n}\ge
\Delta_r-\bar\beta_{r,n}-a_{r,n}$,
so \eqref{d:vtag:32d}'s lower bound is at least
$\delta-2\bar\beta_{r,n}-2a_{r,n}>0$.
Every attempted pair, aborted pair, counter
write, and AFM validation remains subject
to \eqref{d:vtag:2}--\eqref{d:vtag:2d} and \eqref{d:vtag:21e}--\eqref{d:vtag:21h}.
\end{proof}

If the transfer and drift allowances are certified
only on a separate simultaneous physical-enclosure
event of probability at least $1-\eta_T$, the
unconditional lower bound in \eqref{d:vtag:32dpp} is
$1-\eta_A-\eta_T$. At a later decision, widening
each stored $\beta_{r,j}$ to a valid allowance
for the current reachable target law can only reduce the lower bound used for admission. The same completed-mark
concentration event remains valid. Reducing this allowance requires a newly justified enclosure or fresh paid pairs. In a stationary exactly matched
test unit, $\eta_T=0$ and $\beta_{r,j}=0$.

\begin{prop}[Limits of observation before admission]\label{loc:learning-main-5246}\label{d:rV45}
Suppose that under every admissible preadmission experiment two physical laws induce the same joint distribution of the paid observation history up to and including the stopping decision,
while the target effect $\Delta_r$ of one candidate
is positive under the first law and nonpositive
under the second. Any possibly randomised
admission decision measurable from that
preadmission history, with the same independent
internal random-seed law, has the same admission
probability $p$ under both laws. Consequently
its false-admission probability under the
second law and its detection probability under
the first law are both $p$. For these two physical laws, no such decision can have a false-admission probability at most $\alpha$ and a detection probability greater than $\alpha$.
\end{prop}
\begin{proof}\label{loc:learning-main-5262}
The two laws agree on the sigma-field generated
by all available preadmission data. Applying
one decision kernel to identical input laws
gives identical output laws.
\end{proof}

\begin{lem}[Identifying four unlabelled readouts by intervention]\label{loc:learning-main-5269}\label{d:rV46}
Consider a registered finite test and target
interface with exactly four raw readout
ports $Z_1,\ldots,Z_4$ and an unknown
fixed permutation $\pi$ such that
$Z_{\pi(k)}=(v_k+1)/2$ for
$k\in\{w,c,d_1,d_2\}$. The controller
is given port numbers and paid action
codes, but no port-to-margin labels.
The same physical wiring template is
used by the target and its protected
test shells. Before a challenge, fund three matched interventions and complete their paired readings. The first imports one work packet into a test boundary below its cap. The second raises $d_1$ from zero to one with threshold $D_1=2$. The third raises $d_2$ in the same way. Each intervention changes only its named focal register at the prepaid snapshot. The companion shell incurs the same readout and preparation costs. The work import counts as an environmental input. The damage operations relabel prepared stock sites without creating packets. Each readout and each disposal of a shell incurs a cost.

The three exact target signatures
of paired port differences are
one-sparse, with nonzero absolute
amplitudes
$\delta_w=1/[2(W+2)]$ and
$\delta_{d_1}=\delta_{d_2}=1/4$.
Let every completed paired difference
lie in $[-1,1]$, with conditional
mean differing from that target
signature by at most a predictable
allowance $\beta$ for each port.
For $n$ completed pairs of each
of the three interventions, put
\[
a_n^{\rm port}=
\sqrt{\frac{2\log(24n(n+1)/\eta_{\rm port})}{n}}.
\]
Simultaneously at all attained
counts, with probability at least
$1-\eta_{\rm port}$, choosing the
largest absolute empirical response
in each intervention row identifies
$\pi(w),\pi(d_1),\pi(d_2)$ whenever
$\min_k\delta_k>
2(a_n^{\rm port}+\beta)$.
The remaining port is $\pi(c)$.
No target viability coordinate is
then used by \eqref{d:vtag:32e} until its port
mapping, scale, and readout debit
are recorded. If the wiring differs
between test and target or the
transfer allowance exceeds the
separation, the rule abstains.
\end{lem}
\begin{proof}\label{loc:learning-main-5323}
For each fixed intervention and port,
the centred completed differences
have the same conditional
$e^{\lambda^2/2}$ bound used in
\eqref{d:vtag:32dpp}. For fixed $n$, the probability of reaching that count with an absolute deviation exceeding $a_n^{\rm port}$ is
at most $2e^{-n(a_n^{\rm port})^2/2}
=\eta_{\rm port}/[12n(n+1)]$.
There are twelve intervention-port
cells. Summing over cells and
$n\ge1$ gives the simultaneous
claim, including adaptive stopping
and failed attempts. A true
nonzero signature has empirical
absolute response at least
$\delta_k-\beta-a_n^{\rm port}$.
Every other port has response at
most $\beta+a_n^{\rm port}$.
The displayed strict gap selects
the unique correct port. A
permutation then fixes the fourth
port by elimination.
\end{proof}

This identification argument relies on the specified four-port interface. In the work-exchange example \eqref{d:vtag:37}, the
three interventions can be added
as local protected-shell channels
before the action window. These channels supply a
physically imported high-store
packet and two one-site impact
reactions on prepared damage
sites. They do not encode the
hidden routing mode, and the same
four-port permutation may be
unknown in each domain. Their
positive construction and readout
cost and the material export of
the paired shells enter \eqref{d:vtag:37f} and \eqref{d:vtag:49}.
Additional raw decoy ports,
coupled probe effects, or
changed target wiring require
new separating interventions.
Proposition~\ref{d:rV45} gives the corresponding limit when the available observations cannot distinguish the two laws.

In the matched two-channel construction, hold the second repair stock in its safe state and require completion of the first repair by its lethal deadline. The normalised difference in survival with and without the first channel is $\Delta=C_RR_1(\theta_1)>0$ in this protected context. The transfer error from the staged assay is exactly $\beta=0$. Now suppose the target and the paid test unit share the same fixed but unknown permutation of their readout wires.
The syntactic pool \eqref{d:vtag:32dp} still contains
the one-step repair program under that
permutation. Its index and the correct wire
are not supplied to the controller. A
finite number of completed pairs makes
its VCM lower bound positive on the
coverage event. A concrete finite sequence
of successful intact assays, failed
ablated assays, paid writes, and later
successful AFM validation has positive probability under the specified positive rates and work guards. Thus the
record-admission step can succeed without
a pre-labelled raw sensor. Identifying one such record does not recover the four physical coordinates required by \eqref{d:vtag:32e} from
arbitrary raw wires. Section~\ref{d:V:sec:joint-interfaces}
uses the two explicit wiring templates.

\par\Needspace{5\baselineskip}\noindent\textit{From evidence to a decision.}\enspace Once a record qualifies for protection, the controller must still decide whether to change the working system. It compares the options from the state that remains after paying to evaluate them.

For any action bundle $b$, let $F_{b,k}$ and $S_b(H)$
include the complete work debit, latency, AFM state
change, and physical generator, as in \eqref{d:vtag:19} and \eqref{d:vtag:27}.
Using only the paid confidence sets, construct
simultaneous intervals
$[\underline F_{b,k},\overline F_{b,k}]$
and $[\underline S_b,\overline S_b]$ that contain
the true values. A finite library of bundles consists
of inaction, available CR control actions, a proposed
AFM update, and their affordable combinations with
finite allocations for sensing, computation and memory.
It is enumerated in fixed lexicographic order.
Before selection, the controller pays a specified positive cost for arithmetic and memory access for each bundle it evaluates.
If the work store cannot fund further evaluations,
the rule stops enumerating bundles and considers only those already evaluated. Start every comparison from the same state after paying for all evaluations, including partial ones. If that state has changed, use only bounds valid there and charge any recomputation.

Take inaction after evaluation as the baseline $0$. The possible decline in margin $k$ is $q_k=[v_k(x)-\underline F_{0,k}]_+$, and $u=1-\underline S_0(H)$ is the upper bound on the risk of failure. If $\sum_k q_k>0$, set $\omega_k=u q_k/\sum_jq_j$. Otherwise set every $\omega_k=0$. Keep these weights fixed for one AFM
transaction. On a certified trust ball
$\|\theta'-\theta_t\|\le r$, define the
stored affine local physical surrogate
\[
\widehat F_{0,k}(\theta')=
\widehat F_{0,k}(\theta_t)
+\widehat J_{0,k}(\theta'-\theta_t),
\qquad
\epsilon_{F,k}(r)=\epsilon_{0,k}
+\epsilon_{J,k}r+\tfrac12L_kr^2,
\]
where the rational coefficients are from
either paid rate enclosures propagated
through \eqref{d:vtag:20}, or paid mean and Jacobian
assays \eqref{d:vtag:21a}--\eqref{d:vtag:21c} with their \emph{full}
transfer term. Take $\epsilon_{J,k}$ to bound the Euclidean norm of the row error, for instance by the square root of the sum of squared entry bounds rounded upwards. Here $L_k$ is a certified physical curvature bound. Taylor's
theorem and \eqref{d:vtag:21c} give
$|F_{0,k}(\theta')-\widehat F_{0,k}(\theta')|
\le\epsilon_{F,k}(r)$ on the ball.
Define the internal surrogate loss
\begin{equation}\label{d:vtag:32e}
\widehat\ell_t(\theta')
=-\sum_k\omega_k\widehat F_{0,k}
  (\theta';\widehat\nu_t,\widehat\xi_t).
\end{equation}
A fixed rule selects a representative generator and posterior from the sets obtained at the stated cost. These determine the affine coefficients. The gradient of $\widehat\ell_t$ is a finite rational linear combination of the stored rows. AFM receives this exact gradient of the internal surrogate together with the registered behaviour map. The approximation enters when the surrogate is used to predict the physical response. AFM may return its
ordinary base, shield, sketch, and record update
only after its own capacity, consistency, support,
smoothness, comparator, and retention checks pass.
The rule also rejects any parameter step leaving
the certified trust ball, so the physical surrogate
error bound remains applicable. If the rows needed
for this loss cannot be represented in the declared
memory, the controller skips the AFM update. The rule does not treat a Frequent Directions sketch as an exact gradient for an unmeasured response. If AFM fails its checks, the learning option is unavailable.

For each affordable evaluated bundle $b$, compute
its lower and upper pathwise survival bounds after
all debits. Select the lexicographically first
maximiser of $\underline S_b$ among those satisfying
\begin{equation}\label{d:vtag:32f}
\underline S_b(H)>\overline S_0(H),
\qquad
\underline F_{b,k}\ge0
\quad\text{for every registered vital margin }k.
\end{equation}
If this set is empty, choose no-op. The work and material balances include the cost of admitting and releasing records, calibrating the model, evaluating bundles and executing the selected actions. The controller receives no outside information if calibration fails or it cannot afford the computation.
A fixed round-robin schedule assigns fresh coupons to the finite list of sensors, contexts and actions. With unlabelled inputs, it uses the program pool in \eqref{d:vtag:32dp}. Testing continues until each eligible cell reaches its specified finite calibration count.
A paid check of syntax and feasibility may mark a cell
ineligible for that block only when its
action code has no permitted transition
from the registered starting state. This
local check yields no positive evidence
or claim about other states.

A temporarily
unfunded cell is deferred and retains its
previous count. Thereafter the table is frozen
until a predeclared expiry $T_{\rm exp}\in
\mathbb N\cup\{\infty\}$. At a finite expiry time the controller pays to erase the superseded counts and begins another round-robin block at the stated cost. Taking $T_{\rm exp}=\infty$
is valid only under the declared stationary law.
If the environmental law can change, the separate paid
round-robin sentinel schedule \eqref{d:vtag:17a}--\eqref{d:vtag:17b} continues
after calibration. A trigger simultaneously invalidates the old intervals for the predictor and action values and restores the full range of rates and posterior probabilities consistent with the assumptions. The controller pays to erase the old counts before it starts a new calibration block at the specified cost.
AFM retains protection for each record until its own outcome evidence \eqref{d:vtag:26a}--\eqref{d:vtag:26c} authorises release.

For a finite declared nonstationary horizon, fix a
finite maximum $B$ of calibration blocks and allocate
the joint error budget across them before observing
data. If all $B$ blocks are used, the rule retains
only bounds justified by the remaining prior rate box
and abstains from uncertified learning. The block
counter and error allocations occupy declared slots.
Coupons are
attempted only while the reserve guard is met.
Their first-passage survival is part of the full
policy comparison before acquisition or recalibration.

\begin{thm}[Guarantees of the proposed VCM rule]\label{loc:learning-main-5507}\label{d:rV47}
Suppose that the intervals for the rates, posterior, transfer from the trial and any other empirical inputs jointly cover the true physical process with probability at least $1-\eta_C$, the finite
action library and memory capacity are declared,
and every AFM call is admitted only after its exact
AFM hypotheses are interval-certified for the
surrogate loss \eqref{d:vtag:32e}. Write $C$ for the joint coverage
event. Include measured action values, margin or derivative rows and the outward numerical enclosures whenever used. Certified images of already covered inputs require no new error allocation. Separate empirical enclosures use their shares of $\eta_C$. Parts (i)--(iii) hold at every completed decision on $C$.
Part (iv) gives error probabilities for the entire experiment.
\begin{enumerate}
\item[\textup{(i)}] Work and material guards remain satisfied.
The chosen action is measurable with respect to the internal history and the available records.
\item[\textup{(ii)}] Compared with inaction after evaluation, any selected nontrivial bundle strictly increases the probability that the same individual survives throughout $H$. It also satisfies every lower bound on a registered vital mean margin in \eqref{d:vtag:32f}.
\item[\textup{(iii)}] If the chosen bundle includes an accepted AFM
step with nonzero projected surrogate gradient and
positive surrogate comparator gain, its
\emph{surrogate} persistent-gain fraction obeys
AFM's $\widehat\lambda\kappa/3$ bound. If a
protected surrogate behaviour has endpoint tolerance
$\epsilon_{\rm AFM}$ and its physical mapping has
uniform endpoint error at most $\epsilon_F$, the
corresponding actual physical behaviour changes by
at most $\epsilon_{\rm AFM}+2\epsilon_F$.
The additive error and debit bounds in \eqref{d:vtag:24b}--\eqref{d:vtag:24c} apply to the actual scalar physical gain when their premises hold.
\item[\textup{(iv)}] Let $E_A$ be admission of any of the $R$
predeclared records with nonpositive target effect in the test
\eqref{d:vtag:32d}. Let $E_R$ be any release under a registered
null of no positive effect. The respective budgets are
$b_A=\eta_A$ and $b_R=\sum_j\alpha_j$, counting each fresh
release test separately. Admission counts accumulate over the
registered stream. A restart of either test requires its own
allocation unless the original process continues. For either
$(E,b)=(E_A,b_A)$ or
$(E_R,b_R)$, if the corresponding transfer inequalities for the
sampling law hold on $C$, then
\[
  \Prob(E\cap C)\le b,\qquad
  \Prob(E)\le\min\{1,b+\eta_C\},\qquad
  \Prob(E\mid C)\le\min\{1,b/\Prob(C)\}
\]
where the last bound requires $\Prob(C)>0$. When both transfer
inequalities hold on $C$,
$\Prob(E_A\cup E_R)\le\min\{1,b_A+b_R+\eta_C\}$.
If the admission transfer bound of Theorem~\ref{d:rV44} holds
almost surely, $\Prob(E_A)\le b_A$. Under the score nulls of
Theorem~\ref{d:rV38}, $\Prob(E_R)\le b_R$. The same levels apply
conditionally on $C$ if the respective sampling and transfer
hypotheses hold under the conditional law itself.
\end{enumerate}
The admission budget concerns the tested physical effect. AFM's
separate validation has its own allocation. These guarantees do
not establish discovery of every vital invariant or superiority
of the pre-acquisition policy over its comparator.
\end{thm}
\begin{proof}\label{loc:learning-main-5568}
For parts (i)--(iii), apply Proposition~\ref{gate}. The work checks here are \eqref{d:vtag:2}--\eqref{d:vtag:2c} and \eqref{d:vtag:21e}--\eqref{d:vtag:21h}. The paid posterior and the fixed order of comparison make \eqref{d:vtag:32f} an internal decision. Use the loss \eqref{d:vtag:32e} and the three certified endpoints of \eqref{d:vtag:24b}--\eqref{d:vtag:24c}.

For (iv), take means under the original sampling law. At each
attempt let $\mu$ be the conditional mean of its paired difference
$D$ given the history before the attempt and completion of the pair.
Use no increment on an incomplete attempt. The centred process in
the proof of Theorem~\ref{d:rV44} bounds the probability of reaching
count $n$ for record $r$ and exceeding the sampling radius by
\[
  2\exp(-na_{r,n}^2/2)=\frac{\eta_A}{R\,n(n+1)} .
\]
On $C$, the transfer inequality
$|\mu_{r,j}-\Delta_r|\le\beta_{r,j}$ for each retained pair relative to the target at the decision makes such a deviation
necessary for $L_{r,n}>0$ when $\Delta_r\le0$. Summing over
records and counts gives $\Prob(E_A\cap C)\le\eta_A$.

The release rule uses the fixed episode allowance $\bar\beta_j$
and the mixture \eqref{d:vtag:26a}. Under the registered null,
on $C$ each scored pair in the same null episode through a false crossing satisfies
$\mu\le\bar\beta_j$. Thus $D-\bar\beta_j\le D-\mu$ on those
paths. For each $\lambda>0$, replacing the score by $D-\mu$
in \eqref{d:vtag:25} gives a nonnegative supermartingale starting at one under the original law. Indeed the conditional
exponential moment on completion is at most $e^{\lambda^2/2}$
and an incomplete attempt multiplies the process by one.
Integrating against the fixed half-normal density preserves this
property. A crossing on $C$ forces the centred mixture to reach
$1/\alpha_j$, with probability at most $\alpha_j$ by Ville's
inequality. This also proves the bound for a predeclared single
tilt. Further gates can only prevent release. Summing over the
registered null tests gives $\Prob(E_R\cap C)\le b_R$.

For a marginal bound, add $\Prob(C^c)$ once, including for the
union. For a conditional bound, divide the joint probability by
$\Prob(C)$. When a transfer bound holds almost surely, the same argument needs no allowance for missed coverage. Repeating the
argument under a conditional law requires control of the means
under that law. Selection by a coverage event computed from the
scores can change those means. For instance, use one record, $100$ independent fair signed pairs, zero true effect, zero transfer bias and $\eta_A=.05$. The radius at $100$ is less than one. The positivity screen therefore passes on the all-positive string. An enclosure that covers exactly on that string has coverage $2^{-100}$, yet conditional on coverage the screen is certain to give a false positive.

For a more general receipt event $B$ of positive probability, a conditional level $\eta$ on a false decision $F$ requires $\Prob(F\cap B)\le\eta\Prob(B)$. A bound $\Prob(F)\le\eta$ alone gives at most $\min\{1,\eta/\Prob(B)\}$ after selection.

\end{proof}

To compute each finite-state interval without assuming that an exact matrix exponential is available at no cost, choose a uniformisation rate $R_Q$ above every exit rate in the rate box. For a
representative killed subgenerator $Q$, let
$P=I+Q/R_Q$. The partial sum
\begin{equation}\label{d:vtag:32g}
e^{-R_QH}\sum_{j=0}^{N}
\frac{(R_QH)^j}{j!}P^j\mathbf1
\end{equation}
has componentwise error at most
$\Prob\{\operatorname{Pois}(R_QH)>N\}$.
The tail can be bounded to any prescribed positive precision with finite $N$. A rational
rate grid chosen so every admissible generator
is within $\delta_Q$ in
$\|\cdot\|_{\infty\to\infty}$ of a grid point,
plus the Duhamel allowance $H\delta_Q$,
bounds intermediate rates.
Posterior uncertainty contributes its total-variation
radius. Interval arithmetic adds a declared rounding
allowance. Account for the work required by each matrix--vector multiplication and the memory slots occupied by each stored interval. Insufficient work causes abstention.
For an entirely rational finite implementation,
write $\mu=R_QH$ and choose integers $m>\mu$
and $N$ with $N+2>\mu$. The elementary bounds
\begin{equation}\label{d:vtag:32gp}
\left(1-\frac{\mu}{m}\right)^m
\le e^{-\mu}\le
\left(1+\frac{\mu}{m}\right)^{-m},
\qquad
\Prob\{\operatorname{Pois}(\mu)>N\}
\le
\frac{\mu^{N+1}}{(N+1)!}
\frac{1}{1-\mu/(N+2)}
\end{equation}
converge to the exact exponential and zero, respectively, as $m,N$ increase. They give a terminating procedure for enclosing \eqref{d:vtag:32g} at any declared positive
precision using only paid rational arithmetic.
The exponential bounds follow from
$1-x\le e^{-x}\le(1+x)^{-1}$ for $0<x<1$.
The tail bound follows because successive
terms after $N+1$ have ratio at most
$\mu/(N+2)<1$ and $e^{-\mu}\le1$.
With $d$ safe joint states, one dense rational
representative, one terminal vector and at most $N$ matrix-vector
recurrences, a direct sequential implementation
uses at most
$2(N+1)d^2+2(N+1)d+4N+2m+20$
interval arithmetic primitives, apart from the
separately counted construction of the rational
generator entries and their error radii. It holds
one $d\times d$ matrix, four $d$-vectors, and at
most $C_{\rm par}+12$ scalar parameter and
accumulator slots.

Include one division per entry and one addition per diagonal in forming $P$. They fit into the $2d^2$ allowance in the term with $N+1$ in place of $N$. Each primitive operation is counted at a specified word width. On a fixed finite rational table with nonzero divisors, take the maximum numerator and denominator lengths over all used intermediate results, including the preparation and comparison operations. Supply these widths or use outward rounding and charge multiword operations explicitly. The width may grow with the table. Charge for each additional terminal vector, branch, grid evaluation and interrupted computation that the controller executes.

A grid of $G$ representatives uses the declared $C_{\rm par}$ slots for its rate and posterior enclosure. It multiplies the operation count by $G$ but can reuse the slots sequentially. Each primitive has a specified positive work debit
$c_{\rm arith}$. The exact executed count is
charged in \eqref{d:vtag:2} before the bundle can enter \eqref{d:vtag:32f}.
If a work or storage check fails, the rule retains its last justified enclosure. The operation bound includes an allowance for computing the exponential enclosure.
For a deterministic internal deadline, perform this
calculation on each homogeneous phase and compose
the resulting substochastic kernels with the explicit
deadline transition. The phasewise error allowances
add.

For a margin equal to $-1$ on death, either include the absorbing state in the matrix dimension or apply the killed kernel to the live vector $v_k+1$ and subtract one after averaging. For each phase, the truncation error is at most the sup norm of the vector actually propagated times the omitted Poisson tail. Scale the rate and posterior errors to the payoff range as well.
For one unannounced rate-law switch at an unknown
time $t\in[0,H]$, with killed generators before and after the switch
$Q_0,Q_1$ and a specified substochastic transition
kernel $M$ at the switch, the safety function is
$f(t)=\nu e^{tQ_0}M e^{(H-t)Q_1}\mathbf1$.
Its derivative obeys
$|f'(t)|\le\|Q_0M-MQ_1\|_{\infty\to\infty}$
because the killed semigroups and $M$ are
sup-norm contractions. A rational switch-time
grid of mesh $h$ including both endpoints therefore adds at most
$h\|Q_0M-MQ_1\|_{\infty\to\infty}/2$
to the extrema computed at its nearest grid points.
Rate-box and rounding allowances add as above.
For $M=I$ this is the bound
$h\|Q_0-Q_1\|_{\infty\to\infty}/2$.
This supplies a terminating finite procedure for
the gate's bounds in the declared finite-state
physical process, while continuous AFM updates
remain subject to their own certified computation.

\subsubsection{Choosing among affordable tests}

One packet can pay for a measurement, a more precise calculation, extra memory or an update. Which use gives the greatest probability of continued service? The value of information and the value of computation provide the decision criterion \citep{adaptBlackwell,adaptRussell}. To apply it here, the proposed extension of VCM charges every option to the same physical store and includes the time spent deciding. Each nontrivial terminal action must still pass the gate in \eqref{d:vtag:32f} and any applicable AFM checks. AFM bounds the gain from an update. Comparing that use of a packet with spending it on a diagnostic or on CR requires the continuation probabilities of the complete programs.

Fix a finite horizon $H$ and a finite set of physical operations, each with a finite alphabet of observable marks. Specify a finite menu of AFM and CR operations, rational precision levels and timed actions. Bound the work and memory available, impose a positive minimum charge per controlled operation and allow at most $L$ controlled steps. In a fixed order, enumerate all finite programs $\pi$ that obey these limits and can branch on observations. A step may be a paid coupon attempt, a refinement of a numerical interval, a memory write or erasure, a registered AFM operation, a CR operation or an ordinary control action.
An AFM operation fixes the addresses and checks the full outputs for the protected, current and candidate responses. It includes all feasibility, capacity and numerical checks at the endpoint. In the combined two-channel example, its physical margin kernel is \eqref{d:vtag:32af}, its post-mark gradient is
\eqref{d:vtag:32aj}, and the finite endpoint writes and the operation that clears only the current node are specified in \eqref{d:vtag:32ah}. All these operations incur costs.
When records turn over, starting a new test for release of a persistent record requires the same funded initialisation and closure as in Lemma~\ref{d:rV65}. An earlier e-process score supplies no fresh evidence for a new physical null hypothesis.

Precision level $\ell$ has outward error bound $\epsilon_\ell$, positive work cost $c_\ell$ and memory requirement $m_\ell$ slots. The number of observations and the number of bits retained also determine charges for work and memory. Each increase in precision requires its associated operation.
Every program has a finite
observable outcome alphabet $\mathcal Y_\pi$,
which includes sensed work and memory state and
any predeclared finite clock bucket. It also
includes a timeout outcome at $H$ for an
unfinished but still viable prefix and an
abort outcome for a guarded fallback.
Its hidden physical state is never an outcome.
Let $K_{\pi,y}(dt)$ be the substochastic
completion-time kernel on the full same-lineage
state, including every prefix debit, latency,
and reaction. After integration over time and summation over all outcomes, the missing mass accounts for death before completion.
The kernel records completions with observed outcome $y$ at time $t$. For the
timeout outcome, $K_{\pi,\mathrm{timeout}}$
places all alive unfinished mass at $t=H$,
and its terminal kernel is the identity at zero elapsed time.
Let $P_{b}(s)$ be the killed continuation kernel
for a terminal bundle $b$, including its further
debits and its AFM and CR transitions. For a
leaf choice $b_\pi(y)$ from the finite registered
action menu, the exact
full-program continuation probability is
\begin{equation}\label{d:vtag:32s}
V_\pi^H(\nu)=
\sum_{y\in\mathcal Y_\pi}
\int_{[0,H]}
\nu K_{\pi,y}(dt)
P_{b_\pi(y)}(H-t)\mathbf1.
\end{equation}
Write $\mathcal T_\pi(H)$ for the substochastic
matrix obtained from the sum and integral in
\eqref{d:vtag:32s} before multiplication by $\nu$ and
$\mathbf1$. If an evaluation prefix $E$ has
observable outcomes $o$ and the rule subsequently chooses program $\Phi(o)$, its exact
\emph{pre-evaluation} value is
\begin{equation}\label{d:vtag:32tp}
V_{E\Rightarrow\Phi}^H(\nu)=
\sum_o\int_{[0,H]}
\nu K_{E,o}(dt)
\mathcal T_{\Phi(o)}(H-t)\mathbf1.
\end{equation}
The outcome set includes evaluation abort and
timeout, so \eqref{d:vtag:32tp} charges failed computation
and survival while computing as well as a
completed selection. If evaluation times out, the policy applies the identity action with zero duration.
An abort follows its explicitly priced fallback.
The no-extra-program option $\pi_0$ has a
zero-duration identity prefix and takes the
current certified direct action from \eqref{d:vtag:32f},
including its no-op fallback. Each allocation of memory, precision and computation defines a different program with its own kernel. No information or
arithmetic improvement is assumed free.
The finite program grammar and candidate descriptors
occupy declared controller slots in $\mathsf M$.
The controller pays for constructing, reading and erasing each descriptor. A program whose
descriptor cannot be stored is not enumerated.
The scalar $V_\pi^H$ orders complete policies by
their probability of staying inside the declared
multidimensional viable set. The lower bounds in \eqref{d:vtag:32t} still apply separately to every component at each leaf.

\begin{thm}[Choosing a program from a finite library]\label{loc:learning-main-5791}\label{d:rV48}
At one completed decision epoch, let a fixed finite
evaluation prefix $E$ enumerate and bound every
program in a predeclared library $\mathfrak P$,
stopping at the last fully affordable program if
work or slots run out. The controller excludes any partially evaluated candidate but still pays for every operation already completed.
The controller pays for sensing, arithmetic, memory and waiting before it compares the programs. The baseline $\pi_0$ remains in the
evaluated prefix with a conservative $[0,1]$
value interval if no sharper bound is affordable.
Before observing any data, allocate a single error budget $\eta_G$ across the finite
raw cells, rates, AFM measurement rows, and
stage-to-operation transfers needed by the library.

Apply the union bound to the failure probabilities associated with the paid bounds in \eqref{d:vtag:6}, \eqref{d:vtag:14}--\eqref{d:vtag:17},
and \eqref{d:vtag:21a}--\eqref{d:vtag:21d}. The probability that all underlying quantities are covered simultaneously is at least
$1-\eta_G$. Unmeasured primitives retain their
full physical boxes. A missing transfer
certificate prevents use of that staged estimate,
leaving only an independently justified
generator-derived outer bound. The enclosure must preserve the dependence structure of the marked kernels.
Marginal rate intervals alone cannot justify treating the rates as independent. From the resulting common
post-evaluation conditional state distribution,
propagate that same joint
parameter enclosure through each program's
killed kernel with outward arithmetic to obtain
intervals $[\underline V_\pi,\overline V_\pi]$
for \eqref{d:vtag:32s}. For each leaf $y$, let
$F_{\pi,y,k}$ be the conditional physical
mean of registered vital margin $k$ after its
terminal action, with an outward lower bound
$\underline F_{\pi,y,k}$ uniform over the
leaf's clock bucket and hidden-state enclosure.
A leaf is reachable when some admitted physical
parameter gives it positive likelihood. The rule never evaluates a conditional probability at a leaf of zero likelihood.
Choose the
lexicographically first maximiser of $\underline V_\pi$
among programs satisfying
\begin{equation}\label{d:vtag:32t}
\underline V_\pi>\overline V_{\pi_0},
\qquad
\underline F_{\pi,y,k}\ge0
\quad\text{for every reachable leaf and registered
vital margin }k,
\end{equation}
and applying the appropriate AFM checks to every AFM call on each branch. At each observed leaf, the controller executes a nontrivial terminal bundle only if it passes the local gate \eqref{d:vtag:32f}. Otherwise it takes the no-op fallback. If no program satisfies \eqref{d:vtag:32t},
execute $\pi_0$. On the simultaneous
coverage event, every selected nontrivial program gives a strictly higher probability of survival of the same lineage through $H$ than $\pi_0$ gives from the same conditional state distribution after evaluation. For each such program the registered margin floors hold at every reachable leaf. The fallback can lack this guarantee. If a previously paid
full-tree enclosure of \eqref{d:vtag:32tp}, computed from
pre-evaluation information over every possible
evaluation outcome and its posterior update,
has a lower
endpoint above the upper value of a direct policy
that skips $E$ from the \emph{pre-evaluation} state
and pays its own chosen operations,
then the gain remains strict after evaluation
costs. Without that latter comparison, no
pre-evaluation net advantage is claimed. The
stored full-tree certificate occupies declared
slots, and its validity after any law change
requires the drift or hidden-mode enclosure
already used by the predictor.
\end{thm}
\begin{proof}\label{loc:learning-main-5871}
Partitioning all alive paths by their first
completed observable outcome, abort, or timeout
and its time, then applying the killed
continuation kernel, proves \eqref{d:vtag:32s} by the law
of total probability. Only physical absorption leaves mass unaccounted for in the sum over outcomes. An
unfinished but alive path is counted by the
timeout kernel. Every program is a finite controller
automaton with branchwise admitted debits.
\eqref{d:vtag:2} and the memory guard give physical feasibility.
On the primitive-coverage event, every true
generator and marked kernel used by every
program lies in the same propagated enclosure.
Outward arithmetic therefore covers all program
values and leaf margins simultaneously, including
the program selected after seeing the data.

If the AFM or local VCM checks fail on a branch, the policy follows the fallback transition whose cost is already included in
$K_{\pi,y}$ or $P_b$. On the event of simultaneous coverage, \eqref{d:vtag:32t} implies
$V_\pi\ge\underline V_\pi>
\overline V_{\pi_0}\ge V_{\pi_0}$.
The registered leaf intervals and actual AFM checks give the remaining stated
conditions. The same argument applies to the
complete evaluation-outcome composition \eqref{d:vtag:32tp}
when its interval is compared with a direct
policy from the pre-evaluation state.
Conditioning only on a favourable observed
evaluation outcome would not establish that
ex ante comparison. Enumeration maximises the certified lower bound over the fully evaluated programs in the finite library. The true maximiser may differ, and the argument gives no guarantee for programs outside the library.
\end{proof}

In a finite-state instance, augmenting the physical
generator by each program's bounded controller
mode and memory bits makes \eqref{d:vtag:32s} an ordinary killed
first-passage computation. The rational bounds and
charged operation count following \eqref{d:vtag:32g} apply to
that augmented generator. Unknown transition
parameters remain in a paid enclosure. If the resulting program interval is too broad, the rule in \eqref{d:vtag:32t}
abstains. A finite uniformisation guard requires
a declared finite upper exit-rate bound. With
no such physical bound the interval is $[0,1]$.
The library may enumerate every integer
allocation of at most the available work packets
and memory slots across raw sensor cells, precision
levels, AFM calls, and CR operations under the
declared depth $L$. This enumeration is finite but may be expensive.

The cost enters the evaluation prefix.
Because every program acts on the full state \eqref{d:vtag:1},
its selected transition kernel can be used as the
policy inside the CR first-return kernel \eqref{d:vtag:8}--\eqref{d:vtag:9}
without a reset or a second work store. Survival
through $H$ alone still does not establish a
successful CR handoff or successor renewal. Those
events must be counted by the same first-return
kernel for the selected program.
AFM's separate false-release budget and retained
behaviour certificate are not consequences of the
allocation inequality. Each invoked AFM transaction
still carries its own admissibility conditions.

\par\Needspace{5\baselineskip}\noindent\textit{The value of a diagnostic test.}\enspace A more accurate test can be a worse use of the remaining time. To compare two tests, we must count the chance of surviving each test as well as its two kinds of error.

\begin{prop}[When a diagnostic improves survival]\label{loc:learning-main-5943}\label{d:rV49}
At a ready state with hidden modes $L,H$ of prior
probabilities $1-\pi,\pi$, let the two terminal
actions have values $S_0(e),S_1(e)$ and a strict
reversal
$A=S_0(L)-S_1(L)>0$,
$B=S_1(H)-S_0(H)>0$. For a paid diagnostic $q$, let $\nu_e$
be the initial distribution in mode $e$ and $s_e$ the probability
of completing alive with a binary mark by the deadline. Among these completions, let $\alpha$ be the probability of mark $1$
in $L$ and $\beta$ the probability of mark $0$ in $H$. Write
$S_{b|y}^q(e)$ for the mean terminal survival given mode $e$ and
completed mark $y$ with action $b$, including actual work,
latency and memory costs. Omit terms of zero probability without
evaluating their conditionals.

Other live outcomes contribute
\[
 U_e=\sum_{y\in\mathcal Y_q\setminus\{0,1\}}
 \int_{[0,H]}\nu_e K_{q,y}(dt)P_{b_q(y)}(H-t)\mathbf1,
 \qquad U_q=(1-\pi)U_L+\pi U_H .
\]
If each binary mark selects its corresponding action, the exact
full value is
\begin{equation}\label{d:vtag:32u}
\begin{aligned}
 V_q={}&(1-\pi)s_L
 [(1-\alpha)S_{0|0}^q(L)+\alpha S_{1|1}^q(L)]\\
 &+\pi s_H[\beta S_{0|0}^q(H)+(1-\beta)S_{1|1}^q(H)]+U_q .
\end{aligned}
\end{equation}
Let $V_*$ be the supremum of full values over
all affordable policies with the same prior,
physical action channels, and resources but
without the new diagnostic observations.
In the one-hit family where no nonlethal focal
observation reveals the branch and delaying
shield installation is dominated, the proof
of \eqref{d:vtag:17j} gives
$V_* =\max_b\{(1-\pi)S_b(L)+\pi S_b(H)\}$.
A strictly positive gap over the comparison class is equivalent
to $V_q>V_*$. Put $V_{\rm inf}=(1-\pi)S_0(L)+\pi S_1(H)$.
If $s_L=s_H=s$ and $S_{b|y}^q(e)=S_b(e)$ for each relevant
completed mark and action, the exact criterion becomes
\begin{equation}\label{d:vtag:32v}
 s\{V_{\rm inf}-(1-\pi)\alpha A-\pi\beta B\}+U_q>V_* .
\end{equation}
When the binary marks exhaust the live outcomes, $U_q=0$.
In general the contribution from completed tests is a lower bound and can therefore suffice to establish a strict advantage.

Sensitivity alone need not justify acquisition. In the separate
case where one action dominates in both modes and observation
changes the state or action set only through cost, the information
value before cost is zero. If each live branch yields at most
the direct value of the corresponding action in its mode, the
probe cannot improve survival.
The strict hazard-switch instance \eqref{d:vtag:17h}--\eqref{d:vtag:17k}
provides a nonempty funded regime satisfying
\eqref{d:vtag:32u}, so the selector can allocate work and
one retained outcome bit to a viability-relevant
probe when its certified gain pays for them.
\end{prop}
\begin{proof}\label{loc:learning-main-6006}
In \eqref{d:vtag:32s}, the two binary kernels in mode $L$
have masses $s_L(1-\alpha)$ and $s_L\alpha$. In $H$ the masses
are $s_H\beta$ and $s_H(1-\beta)$. Multiplying by the respective
conditional continuation probabilities and adding the remaining
integrals gives \eqref{d:vtag:32u}. A live abort receives its
fallback continuation. A live timeout at $H$ receives value one
because the terminal kernel is the identity. Only absorbed
prefixes are omitted from this partition. Under the common factor hypotheses, substitute $S_1(L)=S_0(L)-A$ and
$S_0(H)=S_1(H)-B$ to obtain \eqref{d:vtag:32v}. Nonnegativity
of every integral proves the lower bound. For example, take equally likely modes. Suppose a correct report arrives on time with probability $1/2$ in either mode and the system then survives the selected action with probability $.9$. Let all other trials be live timeouts. The completed mass contributes $.45$, while the whole program gives $.45+.5=.95$. If a single action
dominates, its direct value bounds each live conditional value
in that mode under the stated cost assumption. The live masses
sum to at most one, and that action is available without the
probe.

In \eqref{d:vtag:17h}--\eqref{d:vtag:17k} the strict reversal,
finite paid error control, and arbitrarily small
but positive physical acquisition delay give
a strict net margin. The controller pays for the temporary counts and retains one bit for the decision.

Include the bit's write and upkeep in every affected branch
of \eqref{d:vtag:32s}. The strict gap persists for sufficiently
small positive additional costs by continuity. In the finite
hazard example, the reserve and exposure bounds following
\eqref{d:vtag:17i} give a conditional mean of at least
$1.85e^{-.6}-1>0$ for every vital margin, including on fallback
and live timeout branches. The shield is installed only where
\eqref{d:vtag:17ip} certifies the local improvement for the
remaining horizon. Otherwise the program takes its priced
fallback. The combined calibration error in the program values
can be kept below a quarter of the strict gap, with rounding and
evaluation losses below another quarter. The construction in Proposition~\ref{d:rV50} below gives the
paid reference tests and the outward comparison needed when the
choice of diagnostic itself has to pass \eqref{d:vtag:32t}.
\end{proof}

\begin{prop}[When it pays to choose a diagnostic in advance]\label{loc:learning-main-6047}\label{d:rV50}
In the finite one-switch instance \eqref{d:vtag:17h}--\eqref{d:vtag:17k}, let
$g=V_{\rm inf}-V_{\rm fixed}>0$. Fix a finite
predeclared program library containing the paid
diagnostic-and-action tree used there and the
direct-action baseline. Before collecting data, fix the branching rule in the tree. Choose schedules, sample counts and precision for both the tree and the evaluation prefix to meet the stated allowances. Let $E$ be the finite
paid interval-evaluation prefix for those two
programs, using previously paid calibration but
no new physical rate mark. Give $E$ a positive
work debit, a finite completion deadline
$\delta_E$, and a guarded fallback. Let
$\zeta=\eta_0+\eta_d+\eta_r+\eta_s+
\varepsilon+2\lambda_H\delta$ be the loss
allowance in \eqref{d:vtag:17k}. For any positive
$\eta_E,\xi_E,\varepsilon_E,\delta_E$ satisfying
\begin{equation}\label{d:vtag:32w}
\zeta+\eta_E+\xi_E+\varepsilon_E+
2\lambda_H\delta_E<g,
\end{equation}
there are finite positive physical readout and
computation rates, finite paid calibration counts,
and a finite work reserve for which the rule \eqref{d:vtag:32t},
evaluated before the diagnostic, gives a strictly higher survival probability from the state before evaluation than any policy without that new observation.
\begin{equation}\label{d:vtag:32x}
V_{E\Rightarrow\Phi}^H
\ge V_{\rm inf}-\zeta-\eta_E-\xi_E-
\varepsilon_E-2\lambda_H\delta_E
>V_{\rm fixed}.
\end{equation}
Both programs start from the same distribution of surviving, funded states after calibration and face the same absolute deadline. The comparison includes the entire evaluation $E$ and the diagnostic. This establishes the existence of a funded construction for each admissible choice of the error and time allowances. It leaves open which allocation is best in other settings.
\end{prop}
\begin{proof}\label{loc:learning-main-6080}
Use the numerical family of \eqref{d:vtag:17i} with its declared
physical rate ceiling $.20$. The prior $\pi\in(0,1)$ is specified.
The low-rate baseline alone gives no estimate of the high rate.
We first describe the reference experiments that both policies
can use, then choose their precision and the physical schedule.

\smallskip\noindent\emph{Shared preparation.}
Provide independent protected replicas on which the two reference
conditions can be set separately before the hidden switch. With
$h(k)=1-e^{-k}$, the five Bernoulli means are
\[
 v_*=\bigl(h(\lambda_L),\,h(\lambda_H),\,h(\rho\lambda_H),\,
           h(\gamma),\,b\bigr).
\]
The first three tests record a hit in a unit exposure under low damage,
high damage and shielded high damage. The fourth isolates the
installation hazard, with integrated exposure $\gamma$ and no
background damage. The fifth runs a copy of the scheduled machinery
after evaluation and records whether all required operations finish
in their slots. Its completion probability $b$ excludes focal killing.
These tests use the same physical parameters as the operational
channels. Access to these reference conditions is a feature of this
construction. The controller obtains no high-rate estimate by
extrapolating low-rate data.

Pay for a fixed number of independent repetitions of each test and
for the separate low-rate baseline word $x$ of
\eqref{d:vtag:17a}. Schedule the preparation in padded windows with
outcome-independent work provision. A missed slot in the fifth
test records a zero, with the same provision for reading it as for a
one. The acquisition clocks and the focal survival clock are independent of these potential samples.
Thus conditioning on the positive-probability event of a live,
completed preparation preserves their product law. Both arms inherit
the resulting distribution of records and reserves. The subsequent
switch is independent of the preparation. Neither the samples nor
their acquisition times report which mode is now active.

\smallskip\noindent\emph{Timing and decisions.}
Choose positive $d,\alpha$ so small that
\[
 d<\min\{\delta,\delta_E,1/4\},\qquad
 5\alpha+\lambda_Hd<\min\{\zeta,\varepsilon_E\}.
\]
For the individual allowances in \eqref{d:vtag:17k} take $\alpha$ below $\eta_0,\eta_d,\eta_r$ and $\varepsilon$. Use $\eta_{\rm ref}=\min\{\eta_E,\eta_s\}$ for the joint reference tests. Take $t_s=d/4$ and
$e=(d-2t_s)/2$. Allow $e$ for evaluation, two exposures of
length $t_s$, and another $e$ in total for operations before,
between and after those exposures. If an operation finishes early, wait until the end of its slot.
Missed operation deadlines lead to the priced no-op. On the successful schedule, installation can start at $d$ and has
$2-d$ time remaining, including $\tau_a$.

Use $n$ coupons in each parallel exposure and in $x$.
Conditional on mode $i$, the two potential new words $y,z$
are independent strings of independent bits with mean
$p_i=1-e^{-\lambda_i t_s}$, independent also of $x$ and focal
killing. Read $z$ only after a trigger on $y$. For $J=1$, $T_s=n$,
use radii
\[
 r=\sqrt{\log(2/\alpha)/(2n)},\qquad
 w=\sqrt{\log(2n/\alpha)/(2n)}
\]
for $x,z$ and for $y$, respectively. Call a word typical when
its frequency is within its radius of its generating mean.
Each failure probability is at most $\alpha$. Choose $n$ large
enough that
\[
 2r+2w<p_H-p_L,\qquad
 2r<p_H-(1-e^{-.19t_s}).
\]
Such finite counts exist since both radii vanish. For typical
$x,y$ the detector does not trigger in $L$ and triggers in $H$.
In the latter case a typical $z$ gives a rate interval inside
$[.19,.20]$ by inversion and intersection with the physical range.
Use a no-op on an inconsistent interval. For the widened bounds
$\rho_U=.101$, $\gamma_U=.201$, the shield test \eqref{d:vtag:17ip}
passes with slack since
\[
 .19(2-d)-.20[.1+.101(2-d-.1)]>.201.
\]

For the local gate \eqref{d:vtag:32f} one can also check the
conditional survival comparison at every proposed installation.
Given both new words and survival to $d$, the high-to-low odds are
\[
 \frac{\pi}{1-\pi}e^{-(\lambda_H-\lambda_L)d}
 \left(\frac{p_H}{p_L}\right)^j
 \left(\frac{1-p_H}{1-p_L}\right)^{2n-j},
\]
where $j$ counts hits in $y,z$. The trigger is determined by the
observed words and the paid baseline. For typical high-rate words
$j/(2n)$ tends uniformly to $p_H$. The log likelihood ratio per
bit therefore tends to the strictly positive binary relative entropy
$\KL(p_H\Vert p_L)$. Increasing $n$ if necessary, the posterior
comparison is strict on all these words by the high-mode reversal
for $2-d$. Keep no-op wherever a required strict comparison cannot
be certified. The check uses calibrated parameters as detailed below.
For every reachable live leaf, the reserve bound following
\eqref{d:vtag:17i} gives a uniform positive lower bound
$1.85e^{-.601}-1$ on the conditional mean of each vital margin,
even allowing $\gamma_U$. This covers aborts as well as installations.

\smallskip\noindent\emph{The prospective comparison.}
Consider any fixed finite action table for all words, including exceptional
ones. For $M>0$ paid operations after evaluation use independent
rate-$R$ clocks in slots of length $e/M$, with idle slots on
shorter branches. Choose $M$ to include coupon preparation, readout, table lookup, writes and clean-up. The table
addresses depend only on the finite words. Complete any compilation
of the table during $E$. Use mode-independent slot clocks, independent
of the marks and focal killing. Then
$b=(1-e^{-Re/M})^M>1-\alpha$ for sufficiently large finite $R$.
Pad the schedule so that actuation requires completion of all
slots. Write
\[
 s_e=(1-\pi)e^{-\lambda_L e}+\pi e^{-\lambda_H e},
 \qquad \pi_e=\pi e^{-\lambda_H e}/s_e .
\]
Conditioning on survival through evaluation changes the prior to $\pi_e$.
Let $D$ be the better direct value at $e$ under this posterior,
and $A_x$ the diagnostic value there, both through time $2$.
The latter averages over both potential words, using the table on
successful processing and no-op otherwise. For instance, an
installation in mode $i$ contributes conditional survival
$e^{-\lambda_i(d-e)}S_1(\lambda_i)$ with $H$ in
\eqref{d:vtag:17h} replaced by $2-d$. No-op contributes
$e^{-\lambda_i(2-e)}$.

Multiplying each value by $s_e$ cancels the posterior denominator
and restores the exposure from time zero. By the waiting comparison
in \eqref{d:vtag:17j}, $s_eD\le V_{\rm fixed}$. For every typical
$x$ and every table with the stated behaviour on typical new words,
\[
 s_e A_x\ge V_{\rm inf}-2\alpha-\lambda_Hd-(1-b)
             >V_{\rm fixed}.
\]
Indeed, the probability of an atypical outcome in either new word is at most $2\alpha$ and deferring installation multiplies its full survival by
$e^{-(1-\rho)\lambda_i d}$. The term $1-b$ bounds the loss from
unfinished operations. This counts focal exposure just once.

\smallskip\noindent\emph{Certification from the records.}
On the first four reference probabilities use $h^{-1}(u)=-\log(1-u)$.
Divide the third recovered rate by the positive second rate to
obtain $\rho$. The fourth gives $\gamma$ directly. With $m$ repeats
per test the five empirical frequencies differ from their true values
by at most
\[
 a_m=\sqrt{\log(10/\eta_{\rm ref})/(2m)}
\]
simultaneously except with probability at most $\eta_{\rm ref}\le\eta_E$, by
Hoeffding's inequality and a union bound. Use an outward rational
radius at least $a_m$ tending to zero. Intersect the resulting box
with the declared physical bounds. If the box is inconsistent or
an inversion or comparison is unresolved, use the appropriate
fallback.

At $v_*$ the four inversions, the ratio and the posterior updates
are continuous with nonzero denominators. For a fixed table,
$A_x$ is a finite sum of products of word probabilities, throughput
and conditional survival factors, and $D$ is a maximum of two
continuous functions. The strict local checks on typical high
words persist on a neighbourhood, as do the invariant upper
bounds and the vital floors. For each typical $x$ and each table
passing the typical-word requirements, the strict prospective gap
gives rational bounds $u,\ell$ such that throughout a neighbourhood
\[
 D<u<\ell<A_x,\qquad A_x-\xi_E<\ell .
\]
There are only finitely many words and tables, so one neighbourhood
suffices. On coverage, the empirical box extends at most twice the outward radius from the true probabilities. For sufficiently large finite $m$ the whole box therefore lies inside that neighbourhood. The controller checks
the local inequalities over that box and fixes the resulting table
before propagating its values. It never tests typicality or
coverage. The strict inequalities leave room for outward rounding in rational arithmetic and a sufficiently narrow enclosure of the specified prior. Round the sampling radii strictly upwards by less than the available separation, so a typical high-rate interval overlaps
the physical range even at its upper boundary. Bound the calculation in advance and route
unresolved ties to no-op. Finite precision can thus preserve all
the required strict decisions without exact real comparisons.

\smallskip\noindent\emph{Funding and integration.}
After fixing the diagnostic schedule, its throughput and the
reference counts, bound the number $N>0$ of evaluation operations,
including interval calculations and memory accesses. With independent
rate-$R_E$ clocks in $N$ equal slots of the first epoch,
$(1-e^{-R_E e/N})^N>1-\alpha$ for sufficiently large finite $R_E$.
Supply finite slots for all records, tables and scratch space.
Price every operation, including the shared training, waiting,
aborts and erasure. Start with a full reserve exceeding ten times
the largest possible total debit. Thus the work margin exceeds
$.85$ and no debit changes a damage rate.

For training data on the coverage event and typical $x$, a completed evaluation
certifies the diagnostic in \eqref{d:vtag:32t}, since $D$ bounds the
direct baseline. The selected program has conditional value at
least $A_x-\xi_E$ by maximisation of the lower bound. This remains
true if other programs are evaluated using the same joint enclosure,
retaining full ranges for unmeasured inputs. Average over the
training data, baseline and evaluation clocks, keeping the actual
fallback values in \eqref{d:vtag:32tp}. Discarding only nonnegative
contributions for a lower bound costs at most $\eta_E$ for reference
error, $\alpha$ for an exceptional baseline and $\alpha$ for missed
evaluation slots. Since $s_e\le1$, we obtain
\[
 V_{E\Rightarrow\Phi}^H\ge
 V_{\rm inf}-(5\alpha+\lambda_Hd)-\eta_E-\xi_E .
\]
This implies \eqref{d:vtag:32x} for every allowance in
\eqref{d:vtag:32w}. Randomised waiting without the new observations
remains bounded by $V_{\rm fixed}$ even with the shared reference
data. The bound is averaged over the paid preparation and requires
no favourable selection of its outcomes.
\end{proof}

\par\Needspace{5\baselineskip}\noindent\textit{Paying for another trial.}\enspace The preceding calculation values service up to a deadline. To value the ability to try again, we change the terminal event to a return with the required resources, records and equipment.

\begin{prop}[Choosing a program to renew the capacity for CR]\label{loc:learning-main-6143}\label{d:rV51}
Here $\pi$ denotes the whole finite policy from the
ready state, including $E\Rightarrow\Phi$ when an
evaluation prefix is used. For a program $\pi$
that may initiate a CR attempt, augment the physical state by its finite
controller mode and cycle-reset tags recording whether
assessed role transfer and successor apparatus
renewal have occurred and, if required by the
specified joint event, whether a certified AFM
update completed. Let $K_{\pi,D}$ be the
first-return kernel to the declared ready set
before physical failure and deadline $D$, with
all required tags set. For a finite homogeneous
specialisation, with killed transient generator
$T_\pi$, successful ready-arrival rates $B_\pi$,
and initiation kernel $L_\pi$,
\begin{equation}\label{d:vtag:32y}
K_{\pi,D}=L_\pi\int_0^D e^{tT_\pi}B_\pi\,dt,
\qquad q_{\pi,D}(x)=K_{\pi,D}\mathbf1(x).
\end{equation}
Every AFM, VCM, construction, test, computation,
memory, promotion, and successor-renewal debit
made by $\pi$ belongs to this one killed process.
If the tagged CR transition rates and transfer
relations are registered among the same
primitives, the primitive-coverage event used for \eqref{d:vtag:32t}
therefore also gives simultaneous outward bounds
$[\underline q_{\pi,D}(x),
\overline q_{\pi,D}(x)]$ for its finite
library and ready states. If a program satisfies
$\underline q_{\pi,D}(x)>
\overline q_{\pi_0,D}(x)$ as well as the
branchwise physical gates of \eqref{d:vtag:32t}, then its
actual probability of a funded handoff followed by renewal
exceeds that of $\pi_0$ from that same ready state.
If a stationary selected policy maps a finite ready class
$\mathcal R_*$ into itself on success and has
$q_{\pi(x),D}(x)\ge q_*>0$ for every
$x\in\mathcal R_*$, then for every initial law
supported there,
\begin{equation}\label{d:vtag:32z}
\Prob_\mu(N\ge n)=\mu K_*^n\mathbf1
\ge q_*^n\quad(n\ge1).
\end{equation}
The conditional bound for each row must be verified for the proposed regime of repeated trials. It is not inferred from one successful
handoff or from survival through $H$.
\end{prop}
\begin{proof}\label{loc:learning-main-6192}
The tagged process counts only a first return meeting the stated conditions. Death, failed transfer, failure to renew, an unqualified first return or timeout contribute nothing. In the matrix formula $D$ is the time available after the launch transition. Carry any elapsed launch time in the process or integrate against a timed launch kernel with the corresponding remaining deadline. The first-arrival decomposition that proves
\eqref{d:vtag:8} gives \eqref{d:vtag:32y}, with all program phases included
in $T_\pi$. For a timed hybrid program, use the hitting distribution that defines $K_{\pi,D}$
instead of the homogeneous matrix display.
Joint parameter coverage and outward computation
cover all tagged first-return kernels
simultaneously, so the strict interval inequality
implies the actual rowwise inequality. The
strong Markov property at successive ready
returns gives the equality in \eqref{d:vtag:32z}. Inductively,
if $K_*\mathbf1\ge q_*\mathbf1$ on the closed
ready class, positivity yields
$K_*^n\mathbf1\ge q_*^n\mathbf1$ there.
No independent renewal probability or fresh
work store enters the argument.
\end{proof}

\par\Needspace{5\baselineskip}\noindent\textit{A system with two damaged components.}\enspace We can now evaluate the rule in a single compartment. The constructor and two repair channels share a store. Keeping both channels effective can use work that the constructor will later need.

\begin{lem}[Computing the four VCM margins for the whole system]\label{loc:learning-main-6215}\label{d:rV52}
At a baseline VCM prediction epoch, let the
operative constructor be present, the work
store be at its finite cap $w=W$, and both indispensable damage stocks start at one, with threshold two. Until its outcome is resolved, stock $i$ has repair rate $r_i>0$,
lethal-damage rate $h>0$, and strictly
positive repair work debit $b_i$.
Repair latches that stock at zero.
An independent constructor-loss clock has
rate $d_C>0$ and sends the compartment to
$\dagger$. Lethal damage in either channel
does the same. Take $W$ above the sum
of both repair debits and every controller
guard needed on the compared path.

The baseline
prediction action starts no build or
learning transaction. Fuel input at the
full store is disabled by the cap and
may resume after a repair debit. The finite generator retains these inputs and all subsequent changes to the store. The short interval $\Delta>0$ is a \emph{counterfactual forecast horizon} from the state observed at that cost. It adds no physical waiting period before the challenge.
Its computation and any actual decision
latency are separate paid transitions
in the full action comparison. The constitutive CR challenge begins from the physical state reached after the decision. The baseline forecast supplies no observation of its endpoint.

Use the \emph{entire} viability vector
\eqref{d:vtag:32c} with coordinates $w,c,d_1,d_2$,
all equal to $-1$ at $\dagger$. Write $m_W=(W+1)/(W+2)$ for the full-store score and $C(t)=e^{-d_Ct}$ for constructor survival. Consider component $i$'s potential race in isolation, before imposing survival of the other component and constructor. Write $U_i(t)$ for the probability of neither repair nor lethal damage by $t$, $R_i(t)$ for that of repair winning by $t$ and $S_i(t)$ for their sum. Thus
\[
U_i(t)=e^{-(r_i+h)t},\qquad
R_i(t)=\frac{r_i}{r_i+h}(1-U_i(t)),\qquad
S_i(t)=R_i(t)+U_i(t).
\]
With $\{i,j\}=\{1,2\}$, its exact
constructor and damage-margin means
are
\begin{equation}\label{d:vtag:32af}
\begin{split}
F_{0,c}(\Delta)&=2C(\Delta)S_1(\Delta)S_2(\Delta)-1,\\
F_{0,d_i}(\Delta)&=
C(\Delta)S_j(\Delta)
\{2R_i(\Delta)+\tfrac32U_i(\Delta)\}-1,\\
\Prob(\text{whole system alive at }\Delta)
&=C(\Delta)S_1(\Delta)S_2(\Delta).
\end{split}
\end{equation}
The exact work mean is
$F_{0,w}(\Delta)=
\delta_{x_W}e^{\Delta Q_0}v_w$,
where $Q_0$ includes repair debits,
fuel after a debit, and every absorbing
clock. The short-window expansions for all
four means hold uniformly on compact boxes
of positive rates and take the form
\begin{equation}\label{d:vtag:32ag}
\begin{split}
F_{0,w}&=m_W-
\left\{
\frac{r_1b_1+r_2b_2}{W+2}
+(2h+d_C)(1+m_W)
\right\}\Delta+O(\Delta^2),\\
F_{0,c}&=1-2(2h+d_C)\Delta+O(\Delta^2),\\
F_{0,d_i}&=\tfrac12+
\left(\tfrac12r_i-3h-\tfrac32d_C\right)
\Delta+O(\Delta^2),\\
\partial_{r_i}F_{0,w}
&=-\frac{b_i}{W+2}\Delta+O(\Delta^2),\\
\partial_{r_i}F_{0,c}&=O(\Delta^2),\qquad
\partial_{r_i}F_{0,d_i}
=\tfrac12\Delta+O(\Delta^2),\\
\partial_{r_j}F_{0,d_i}
&=O(\Delta^2)\quad(j\ne i).
\end{split}
\end{equation}
Both the constructor derivatives and the off-diagonal damage derivatives are strictly positive for $\Delta>0$.
Choose $r_1>6h+3d_C$ and
$0<r_2<6h+3d_C$. For sufficiently
small positive $\Delta$ and paid
outward confidence widths below the
strict gaps, \eqref{d:vtag:32e} gives
$\omega_{d_1}=0$ and
$\omega_w,\omega_c,\omega_{d_2}>0$.
The full VCM loss therefore includes work, the constructor and the urgent damage margin.
At a later repair deadline $t_R$,
if both latches and the constructor
must survive, the probability of their joint success is
$C(t_R)R_1(t_R)R_2(t_R)$.
\end{lem}
\begin{proof}\label{loc:learning-main-6313}

Reserve both repair debits initially. Each repair removes its own obligation while subtracting the same amount of work. Every admitted refill increases work, so both clocks retain their specified rates as long as their repairs are pending. Up to death, we can therefore project out the work register when computing the law of the repair and damage races. Work itself still depends on the order of refills and repairs.

For channel $i$, repair by $t$ before
damage has probability $R_i(t)$. The probability of neither event is $U_i(t)$, so
$S_i=R_i+U_i$ is the probability that the channel has avoided lethal damage. The independent constructor
survives with probability $C$. On global
survival the $i$th damage margin is one
if repaired and one half if unresolved.
On any absorbing event every coordinate
is $-1$. Therefore
$F_{0,d_i}=CS_j(R_i+\tfrac12U_i)
-(1-CS_1S_2)$, proving \eqref{d:vtag:32af}.
The constructor margin is one precisely
on global survival and $-1$ otherwise.

For the work row, a Taylor expansion of the finite generator gives
\[
F_{0,w}=v_w(x_W)+\Delta(Q_0v_w)(x_W)+O(\Delta^2).
\]
At $w=W$ the fuel input is disabled.
The two repair jumps lower $v_w$ by
$b_i/(W+2)$ each. The two lethal
damage jumps and constructor loss lower
it by $1+m_W$. All other work-changing
events require an earlier jump or are
disabled by the baseline action, so
they enter only at second order.
This proves its displayed expansion
and first derivative. Expanding
$U_i=1-(r_i+h)\Delta+O(\Delta^2)$,
$R_i=r_i\Delta+O(\Delta^2)$, and
$C=1-d_C\Delta+O(\Delta^2)$ gives
the other rows. Moreover
$\partial_r S(r,t)=
\frac{h}{(r+h)^2}
\{1-[1+(r+h)t]e^{-(r+h)t}\}>0$.
The exact expressions then determine the strict signs of the cross-derivatives and the constructor derivatives at positive times. Analyticity of the finite matrix exponential makes the remainders and their first derivatives uniform on a compact box.

At the stated rates the constructor
and work means fall below their current
coordinates $1,m_W$, the first damage
mean rises above $1/2$, and the second
falls below $1/2$. The lower confidence
bounds in \eqref{d:vtag:32e} preserve those strict
relations when sufficiently narrow.
The positive baseline failure probability gives the multiplier
$u=1-\underline S_0(H)>0$.
The displayed weights follow. Finally,
independence of the three survival
mechanisms gives the deadline product.
\end{proof}
\par\Needspace{5\baselineskip}
\begin{cor}[Two independent physical viability directions]\label{loc:learning-main-6375}\label{d:rV53}
In the combined example with a fixed regime and
$r_i(\theta_i)=r_i^0+\theta_i$,
the target Jacobian of the two
damage margins has
\[
D_\theta(F_{0,d_1},F_{0,d_2})
=
\begin{pmatrix}
\Delta/2+O(\Delta^2)&O(\Delta^2)\\
O(\Delta^2)&\Delta/2+O(\Delta^2)
\end{pmatrix},
\]
so its determinant satisfies
\[
\det D_\theta(F_{0,d_1},F_{0,d_2})
=\Delta^2/4+O(\Delta^3)>0.
\]
Thus the complete four-row
viability Jacobian has rank two for
small positive $\Delta$ in this construction. In the post-mark
family of \eqref{d:vtag:32aq}, the leading term of its second diagonal entry is
$-s(2p-1)\Delta/2$, so the rank
remains two for each fixed $p>1/2$ and all sufficiently small $\Delta>0$.
Sufficiently precise paid measurements can certify this rank. It does
not by itself admit both rows to
AFM's protected registry.
\end{cor}
\begin{proof}\label{loc:learning-main-6406}
Write $\beta=1$ in the direct experiment and $\beta=-s(2p-1)$ after the mark. By \eqref{d:vtag:32ag} the two damage rows equal $\operatorname{diag}(\Delta/2,\beta\Delta/2)+E$, where each entry of $E$ has magnitude at most $C\Delta^2$. For the mixture, keep the posterior fixed and average the two evolved rows. Indeed, the second-order term of
\[
 p e^{\Delta Q_1}+(1-p)e^{\Delta Q_2}
 -e^{\Delta(pQ_1+(1-p)Q_2)}
\]
is $p(1-p)(Q_1-Q_2)^2\Delta^2/2$, which can be nonzero. Expanding the determinant, the two linear error terms have sum of magnitudes at most $C\Delta^3$, and the two quadratic terms contribute at most $2C^2\Delta^4$. For $\Delta\le1$ the determinant therefore differs from $\beta\Delta^2/4$ by at most $(C+2C^2)\Delta^3$. For fixed nonzero $\beta$ the leading term dominates, uniformly on families bounded away from $\beta=0$. For fixed such $\Delta$, propagate the entry bounds of \eqref{d:vtag:21c} through the two products in the determinant. With matched assays one can make these widths arbitrarily small by choosing a small positive difference step, then sufficiently many measurements and sufficient arithmetic precision. On coverage the resulting interval eventually excludes zero. With larger transfer errors the test may remain inconclusive.
\end{proof}

\begin{lem}[The VCM gradient at fixed weights]\label{loc:learning-main-6415}\label{d:rV54}
Use the four physical margins in \eqref{d:vtag:32af}
and the \emph{actual} weights computed by
\eqref{d:vtag:32e} after paid evaluation. Freeze those
weights during one AFM transaction, as
the rule requires. For either a fixed
regime or an observable post-mark mixture
over regimes, write
$\bar F=(\bar F_w,\bar F_c,
\bar F_{d_1},\bar F_{d_2})$ and let
$J^\star=D_\theta\bar F$ be its true
physical Jacobian. The complete
physical-loss gradient and the
controller's paid affine surrogate
gradient are respectively
\begin{equation}\label{d:vtag:32ao}
g^\star=-{J^\star}^{\!T}\omega,
\qquad
\widehat g=-\widehat J^{\,T}\omega,
\qquad
|\widehat g_j-g^\star_j|
\le\sum_{k\in\{w,c,d_1,d_2\}}
\omega_k\delta_{kj}(h,n).
\end{equation}
Here every $\delta_{kj}$ is the
sampling, physical transfer, and
curvature allowance in \eqref{d:vtag:21c}, for
the same post-evaluation starting
distribution and action context.
The fixed transfer term in
$\delta_{kj}$ does not decrease with
sample count.

Both examples use $r_1(\theta_1)=r_1^0+\theta_1$. Perturb only the two repair channels, holding the observed cell and posterior fixed. For either system and any baseline precision, the first component is
\[
 g_1^\star=
 \left(\frac{\omega_w b_1}{W+2}-\tfrac12\omega_{d_1}\right)
 \Delta+O(\Delta^2).
\]
The second-component expansions below also apply with the
actual weights at any precision. For either component and
$\sigma\in\{-1,1\}$, the exact condition for sign $\sigma$ is
$\sigma\sum_k\omega_k J^\star_{kj}<0$ by \eqref{d:vtag:32ao}.
In particular, the sign of a component can depend on the
precision of the baseline estimates even with an exact Jacobian.

The following strict signs are attainable with finite paid
calibration. In the fixed regime take $r_i(\theta_i)=r_i^0+\theta_i$,
the strict urgency region of \eqref{d:vtag:32ag} and fixed
repair debits $b_i>0$. Choose sufficiently large finite $W$,
then sufficiently small positive $\Delta$ and sufficiently
accurate covered baseline margins as specified in the proof.
The full gradient then satisfies
\begin{equation}\label{d:vtag:32ap}
\begin{split}
g_1^\star&=
\frac{\omega_w b_1}{W+2}\Delta
+O(\Delta^2)>0,\\
g_2^\star&=
\left\{
\frac{\omega_w b_2}{W+2}
-\tfrac12\omega_{d_2}
\right\}\Delta+O(\Delta^2)<0
\end{split}
\end{equation}
with the constructor and cross-damage derivatives included
in the second-order terms of \eqref{d:vtag:32ao}.

For the post-mark two-orientation family,
let $s=s_{e_{\rm old}}\in\{-1,1\}$,
take $0<q<r_0$ and opposite signs $s_e$ for the two orientations, set $r_2=r_0+s_e\theta_2$, and write
\[
p=\Prob(\mathrm{flip}\mid
\text{registered observed cell})>1/2.
\]
At $\theta_2=sq$, with $r_1>6h+3d_C$ and
$r_0+q<6h+3d_C$, the same choice of capacity,
window and baseline precision for the four-margin rule gives
\begin{equation}\label{d:vtag:32aq}
\begin{split}
g_1^\star&=
\frac{\omega_w b_1}{W+2}\Delta
+O(\Delta^2)>0,\\
g_2^\star&=
s(2p-1)
\left\{\tfrac12\omega_{d_2}
-\frac{\omega_w b_2}{W+2}\right\}
\Delta+O(\Delta^2),
\qquad \operatorname{sign}(g_2^\star)=s .
\end{split}
\end{equation}
These choices can be made uniformly over a finite registered
posterior set with $p\ge p_{\min}>1/2$.
If the right side of the error bound
in \eqref{d:vtag:32ao} is smaller than half the
minimum strict component magnitude,
the stored $\widehat g$ has the same
signs. AFM receives only this stored
gradient, while the pathwise VCM gate
uses separate paid physical value
intervals.
\end{lem}
\begin{proof}\label{loc:learning-main-6518}
Equation~\eqref{d:vtag:32e} is affine in the four
stored response rows with weights
frozen, so differentiation gives
\eqref{d:vtag:32ao} and the triangle inequality
gives its error bound. At the full
work-store state, \eqref{d:vtag:32ag} gives
$\partial_{r_i}F_w
=-b_i\Delta/(W+2)+O(\Delta^2)$
and $\partial_{r_i}F_{d_i}
=\Delta/2+O(\Delta^2)$.
The constructor and cross-damage derivatives are second order.
Substitution gives the stated general first component and the
second-component expansion in \eqref{d:vtag:32ap}, since the
nonnegative weights sum to at most one. Here survival
bounds are intersected with $[0,1]$, so $0\le u\le1$. After the mark, the
mixture leaves the first repair and the constructor unchanged.
Holding the observed cell and its posterior fixed while varying
$\theta_2$ gives
\[
 \bar r_2=r_0+(1-2p)q\quad\text{at }\theta_2=sq,\qquad
 \partial_{\theta_2}\bar r_2=-s(2p-1).
\]
Mixing the finite-generator expansions gives the second
component of \eqref{d:vtag:32aq} with that multiplier on the
fixed-regime derivative. This step averages the derivatives of
the two responses, without treating a mixture of generators as
the exact response.

For example, the covered but uninformative margin intervals
$[-1,1]$ give $q_{d_1}=3/2$ and $q_w=1+m_W\le2$. With
$u>0$ the first coefficient is strictly negative when
$W+2>8b_1/3$, hence $g_1^\star<0$ for sufficiently small
positive $\Delta$ at that fixed capacity. Improving only the
derivative estimates would preserve this reversed sign.

To obtain a positive first component and the stated sign for the second, put $\bar r_2=r_2$ in the fixed regime. In either family
the true declines in work, constructor and second damage margin
have leading coefficients
\[
 a_w=\frac{r_1b_1+\bar r_2b_2}{W+2}
        +(2h+d_C)(1+m_W),\quad
 a_c=2(2h+d_C),\quad
 a_{d_2}=3h+\tfrac32d_C-\tfrac12\bar r_2 .
\]
All three are strictly positive. The first damage margin has
a strictly negative decline coefficient
$3h+3d_C/2-r_1/2$. Consequently, along any covered calibration
with baseline margin errors $o(\Delta)$, eventually $q_{d_1}=0$
and $q_k=a_k\Delta+o(\Delta)$ for the other three rows.
Writing $A=a_w+a_c+a_{d_2}$ gives
$\omega_k=u a_k/A+o(1)$ on these rows. Here
$u=1-\underline S_0(H)$ is the actual paid risk bound.
It need not converge. It is at least some $u^->0$ on coverage
because the mandatory horizon $H$ remains fixed and even the
best second repair has success bounded away from one on the
compact rate box.

To make the choices uniform, take extrema over the registered
rate and posterior set. Write $a_w^-,a_w^+$ for the minimum
and maximum of $a_w$, $a_d^-=\min a_{d_2}>0$, and $A^+=\max A$.
As $W$ increases, $a_w^+$ stays bounded and $a_d^-$ stays
positive. Choose a finite integer $W$ with
\[
  \frac{a_w^+b_2}{W+2}<\tfrac12 a_d^- .
\]
With the leading weights $u a_k/A$, the first coefficient and
the magnitude of the second are bounded below respectively by
\[
 G_1=\frac{u^-a_w^-b_1}{A^+(W+2)},\qquad
 G_2=\frac{u^-(2p_{\min}-1)}{A^+}
 \left(\tfrac12a_d^--\frac{a_w^+b_2}{W+2}\right),
\]
using a factor of one in place of $2p_{\min}-1$ in the fixed
regime. The second coefficient is negative there and has sign
$s$ in the post-mark case.

One finite procedure requires the intervals covering the baseline margins to have widths at most $\Delta^2$. Then $q_k=a_k\Delta+O(\Delta^2)$
on the three declining rows, so replacing the leading weights
by the paid weights changes each gradient component by
$O(\Delta^2)$. With $W$ fixed, choose a positive rational
$\Delta$ small enough to preserve the strict urgency gaps and
make this error and the finite-generator Taylor remainder each
less than $\min(G_1,G_2)\Delta/4$. For this fixed window the
precision is attainable with the matched aliquots of Lemma~\ref{d:rV34}.
For instance, with independent potential matched samples of a signed
margin in $[-1,1]$ the probability of reaching $n$ observations with error exceeding
$\Delta^2/4$ is at most
$2\exp(-n\Delta^4/32)$. A finite count per registered row and
cell controls the union at the allocated level, leaving half
the width for outward rounding. This charges all samples and
requires completion of the calibration. It makes no claim that
every history reaches the required counts. On coverage the
resulting components in \eqref{d:vtag:32ap} and
\eqref{d:vtag:32aq} have magnitude at least
$\min(G_1,G_2)\Delta/2$.
Choose a rational finite-difference
step $h_{\rm fd}>0$ with the
curvature term in \eqref{d:vtag:21c}, after
weighted summation, below
$\min(G_1,G_2)\Delta/8$.
In the matched-aliquot example
the transfer term is zero, so a finite number of coupons also brings the total statistical error below this bound. Equation~\eqref{d:vtag:32ao}
certifies both stored signs.
The fixed-regime second sign follows
by the same choice. Finally refine
the paid row enclosures to satisfy
the stated error inequality when
their physical transfer allowances
permit it. The calculation never assumes that increasing the sample count removes a fixed transfer bias.
\end{proof}

\par\Needspace{5\baselineskip}\noindent\textit{What the deployed system retains.}\enspace The preceding calculation gives the signs of the loss gradient before projection. The output also includes the protective correction, or shield. We check the sum at each input where protection is required.

\begin{lem}[Checking all AFM outputs after an update]\label{loc:learning-main-6639}\label{d:rV55}
Use three distinct frozen, physically observable
addresses $z_p,z_c,z_a$ separated by more than
four declared support radii. The protected
address $z_p$ is a paid aliquot context with
the second repair stock latched safe and the
first unresolved. The current address $z_c$
has both repair stocks unresolved and includes
the registered stage mark. The actuator address
$z_a$ is a separately wired, observable
parameter-read channel. The frozen representation
maps these registered physical signatures to
the three addresses without using the hidden
regime. Let the two-output base map be
$G_\theta(z)=\theta=(\theta_1,\theta_2)$ at
these addresses, and let compact cardinal
functions $\phi_p,\phi_c$ have disjoint
supports, value one at their own addresses,
and zero at the other address and at $z_a$.
The physical repair actuators read
$G_\theta(z_a)+S(z_a)=\theta$.

At a protected update let the old shield be
$S_t=s_{p,t}\phi_p+s_{c,t}\phi_c$,
with $s_{p,t}^{(1)}=0$ at the first protected commit and thereafter. Let the comparator from the same state accept
$\theta^0=\theta+d^0$, and let AFM accept
the compatible persistent base
$\bar\theta=\theta+d$. The complete requested
current and protected two-output vectors are
$U_t=\theta+d^0+s_{c,t}$ and
$P_t=\theta+s_{p,t}$, respectively. Define
\begin{equation}\label{d:vtag:32ah}
s_{c,t+1}=s_{c,t}+d^0-d,\qquad
s_{p,t+1}=s_{p,t}-d,\qquad
S_{t+1}=s_{p,t+1}\phi_p+s_{c,t+1}\phi_c .
\end{equation}
Then the deployed endpoint matches the
\emph{entire} comparator output at $z_c$,
preserves the \emph{entire} pre-step protected
output at $z_p$, and has zero residual at
$z_a$ and every guard outside the two compact
supports. Its physical actuator uses the
persistent base $\bar\theta$, so the separate
VCM pathwise gate must certify its actual
survival benefit. Two predeclared node slots
and bounded vector coefficients suffice for
one transaction on the compact parameter
and step range. In repeated cycles, after
the current endpoint has been checked and
served, a separately funded operation clears the current node by setting $s_c$ to zero before the next
ready state. It checks that no active
record or candidate requests $z_c$ and
that the protected full output and all
guards are unchanged.

The successor pays for this operation in both work and time. The endpoint theorem applies when the update is accepted. The guarantee for the current endpoint ends when that endpoint is erased.
With $\theta_2\in\{-q,q\}$ at repeated
ready states and protected $P_t$ fixed,
$s_p=P_t-\theta$ remains uniformly
bounded. Writing
and checking both vectors and all guard
constraints have positive declared work costs.
Choose the stored base, comparator step,
compatible step, and node coefficients
rational within declared finite ranges.
The cardinal values at the registered
addresses are exactly zero or one, so
the finite two-vector endpoint equations
can be checked exactly in rational
controller arithmetic. The controller pays for outward-rounded intervals to certify the resulting physical rates and margins. The exact digital equalities alone do not provide this certificate.

At $z_p$, define the registered AFM
behaviour readout
$\psi_p(y)=2C_RR_1(y_1)-1$
on the first component of the \emph{deployed}
two-output vector $y=F_\theta^{[S]}(z_p)$.
The protected residual has
$s_p^{(1)}=0$, so this AFM behaviour map is exactly the physical
continuation margin below. The same
first parameter reaches the physical
actuator at $z_a$. The second output
is nevertheless requested and checked
by the full-output endpoint transaction.
At $z_p$, the registered whole-system
continuation margin after a mandatory first
repair is
$\Phi_p(\theta)=2C_RR_1(\theta_1)-1$,
where $C_R=e^{-d_Ct_R}$ is the
independent constructor-survival factor
and the second stock is already safe.
An intact-versus-ablated first-channel
assay has mean whole-system margin
difference $2C_RR_1(\theta_1)>0$ there.
The true behaviour sensitivity is a nonzero row
parallel to $(1,0)$.

A paid positive scalar
estimate on that structurally known row
supplies the frozen AFM sketch. Its rank-one
protected selection is
$Q=\operatorname{diag}(1,0)$ and
$\Pi=\operatorname{diag}(0,1)$ at every
positive record weight. The current loss
is the paid \emph{complete} affine
physical surrogate
$\mathcal L_t(y)=
-\sum_{k\in\{w,c,d_1,d_2\}}
\omega_k\widehat F_{0,k}
(y-s_{c,t})$ on the full output
$y=F_t(z_c)$. It therefore factors through
the current output array as required by
AFM's endpoint theorem.
\end{lem}
\begin{proof}\label{loc:learning-main-6762}
At $z_c$ the new full vector is
$\bar\theta+s_{c,t+1}
=\theta+d+s_{c,t}+d^0-d=U_t$.
At $z_p$ it is
$\bar\theta+s_{p,t+1}
=\theta+d+s_{p,t}-d=P_t$.
At $z_a$ and outside the support union
both cardinal functions vanish. Distinct
frozen addresses make these finite requests
consistent. The disjoint compact supports
satisfy the stated separation and guard conditions. On a compact parameter and step
range the displayed coefficients have a
finite bound, so predeclared node and
amplitude capacities can contain them.
Because the protected base step has
$d^{(1)}=0$, \eqref{d:vtag:32ah} keeps
$s_{p,t}^{(1)}=0$. In the protected physical context,
global survival of the still-unresolved
first channel and constructor is
$C_RR_1$ and ablation gives
zero, making the displayed global margin
and causal effect exact.

Its Jacobian has only one nonzero entry, in the first coordinate, so a rank-one
sketch with a retained nonzero row has the
stated eigenspace for every positive weight.
Finally $F_t(z_c)=\theta+s_{c,t}$, so the
displayed loss on that full output equals
the stored physical affine surrogate at
$\theta$ and has its paid same-state
gradient. The transaction using compactly supported cardinal functions still performs all of AFM's comparator, retention, descent, capacity and numerical checks. The equalities verify the finite endpoint requirements. All other checks still apply.
\end{proof}

\begin{prop}[Joint rehearsal, viability and functional protection]\label{loc:learning-main-6802}\label{d:rV56}
There is a finite positive-rate instance of \eqref{d:vtag:1}
and a finite funded acquisition path on which
the proposed VCM record-admission rule, an
AFM protected update, and one renewable CR
handoff all execute in the same compartment.
On an open neighbourhood of that instance,
the accepted AFM update strictly improves the
full pathwise continuation probability relative
to the otherwise identical CR-only action,
while retaining a viability-derived protected
behaviour exactly in the ideal calibrated model
and within its certified physical tolerance
under finite calibration error.
\end{prop}
\begin{proof}\label{loc:learning-main-6817}
Take the strict two-regime CR instance of
\eqref{d:vtag:10}--\eqref{d:vtag:13}, sharing its one work store with
two indispensable damage-repair channels.
The two channels have independent repair
rates $r_i(\theta_i)=r_0+\theta_i>0$,
competing damage hazard $h_R>0$, and
deadline $t_R>0$. Their finite-horizon
local first-repair probabilities are
$R_i(\theta_i)=F(r_i(\theta_i),h_R,t_R)$.
Start each at damage stock one with threshold two.
A repair jump returns the stock to zero, whereas a damage
jump or failure to repair by the declared deadline
causes the physical lethal transition. A successful repair remains latched. Any subsequent global failure still changes every scored margin to $-1$.
The whole-system absorbing state is shared by
all four viability coordinates.

The separate short baseline
prediction window $\Delta$ has the exact mean
vector \eqref{d:vtag:32af}, while survival through the
later mandatory repair deadline requires both
local successes and independent constructor
survival, with factor $C_RR_1R_2$.
The fixed finite bundle evaluation is
paid first, followed by the
mode-neutral exact discrete viability
readout, monitor activation, and
counted fuel refill of the
matched-aliquot construction.
Only on completion alive at
$(w=W,c\ne\varnothing,d_1=d_2=1)$
does the rule compute \eqref{d:vtag:32e} and enter
the AFM transaction. Subsequent AFM
write and action debits are included
in the compared pathwise bundles.
Use the three distinct observable frozen
addresses and complete two-output map in
\eqref{d:vtag:32ah}.

The protected context has the
second stock already latched safe, so its
registered \emph{whole-system} margin
$\Phi_p=2C_RR_1(\theta_1)-1$ depends only on
the first physical actuator parameter.
The current context has both stocks
unresolved and uses the full work,
constructor, and damage-margin
surrogate \eqref{d:vtag:32e}, \eqref{d:vtag:32af} on the full current
output. The actuator address lies outside
both residual supports, so its deployed
output is the persistent parameter $\theta$.
The controller pays to prepare, sense and distinguish these physical contexts. None of the addresses reveals the hidden regime.
Protected aliquots use the same repair
chemistry as their registered deployment
context, so their transfer allowance
can be zero. A paid protected
comparison with and without the function of channel 1 has
positive mean global-margin effect
$2C_RR_1(\theta_1)>0$.
For the survival indicator used in admission the mean
difference is half as large, $C_RR_1(\theta_1)$.
The anytime score \eqref{d:vtag:32d} therefore admits
the corresponding physical behaviour
$\Phi=\Phi_p$ after sufficiently many
completed aliquot pairs with positive
probability, given finite work and positive
channel rates. The AFM protected projector
is $\Pi=\operatorname{diag}(0,1)$, with
available projector $A=I$.

Set $r_1=50$, $r_2=5$, $h_R=1$, $t_R=2$, $b_1=b_2=1$ and $d_C=1/k$ for a sufficiently large finite integer $k$. Then $r_1>6h_R+3d_C$ and $0<r_2<6h_R+3d_C$. With $W=2000$ we have $a_w<7$ and $a_{d_2}\ge1/2$ in Lemma~\ref{d:rV54}, so the required capacity inequality holds. Choose a short positive prediction window $\Delta$ and paid baseline precision as in that lemma for \eqref{d:vtag:32ap}.
Equation~\eqref{d:vtag:32ag} then gives
$F_{0,d_1}>v_{d_1}(x)=1/2>
F_{0,d_2}$ while the work and
constructor means lie below their
current coordinates. Paid calibration
with outward error below the strict
gaps makes \eqref{d:vtag:32e} assign
$\omega_{d_1}=0$ and
$\omega_w,\omega_c,\omega_{d_2}>0$.
The first pathway's independently admitted
behaviour remains protected. Keep the work reserve above the required threshold. The complete physical-loss
derivative has $g_1^\star>0$ and
$g_2^\star<0$ by \eqref{d:vtag:32ap}. The
constructor and cross-damage terms
are included in \eqref{d:vtag:32ao}. The controller's
affine surrogate instead has the paid
stored gradient
$\widehat g=(\widehat g_1,\widehat g_2)$.
Choose the finite calibration path
and transfer allowance so \eqref{d:vtag:32ao}
excludes zero on the positive side
for $\widehat g_1$ and the negative
side for $\widehat g_2$. With this capacity the leading magnitude of the second component also exceeds that of the first since $2a_w/(W+2)<a_{d_2}/2$. Take the errors sufficiently small that $\widehat g_1<-\widehat g_2$.

AFM receives the stored estimate alone.
The same-state AFM comparator is
$d^0=-\alpha\widehat g$ and the protected step
is $d=\Pi d^0=(0,-\alpha\widehat g_2)$.
Thus $\Pi A=\Pi$,
$\kappa=\widehat g_2^2/
(\widehat g_1^2+\widehat g_2^2)\in(0,1)$,
the comparator gain is positive for
$\alpha>0$, and
$\Phi(\theta+d)=\Phi(\theta)$ exactly.
Fix a positive rational $z\le1$ small enough for both steps to lie inside the trust ball and their allowed rate ranges. Set $\alpha=z/(-\widehat g_2)$, so $d=(0,z)$ and $\|d^0\|<2z$. The affine surrogate has zero remainder. The first coordinate
stays fixed along the projected segment, so the protected
behaviour and its linear prediction agree exactly. A positive
retention tolerance gives strict slack, while a zero tolerance
is met at equality.
The comparator and the protected base update reach different first coordinates.
Equation~\eqref{d:vtag:32ah} supplies the required
two-node full-output residual, which matches
the entire genuine current comparator
output and retains the entire protected
output at its distinct frozen address.
Its capacity, guard, write, and check costs
are included in the AFM transaction.

We next compare the three actions from the paid productive
observation, then integrate over all reports. The initial orientations
have equal probabilities. Prepare the opposite spare, load the assay
and replace the two spent packets before starting the unit exposure.
For a matched and an unmatched spare, respectively, let
\[
 u_H=F(k,1,1),\qquad u_L=F(1/k,1,1).
\]
These are the probabilities of productive assay before waste or
timeout, and also of service in a separate unit catalytic race
against a unit competitor. The incumbent has the opposite assignment.
Waste and timeout both give silence. A shutter passes only the
report and the required physical coordinates. Elapsed times and
counter histories do not reach the decision port.

Charge one packet for the timer and one for the probe, using
a control debit of one on timeout. A prepaid counter records
fuel admissions during exposure. No balancing debit occurs
until the shutter closes. At most one packet can enter before
the second debit and at most two in total. At closure, after
any timeout debit, spend one packet on control for each recorded
admission. This leaves 1998 in every case. Any pending substrate
remains on the material ledger. Three table lookups cost two
packets each. In this example the balancing debits and lookups
are instantaneous operations at the shutter boundary.
The readout with monitor costs two more packets.
Use a read clock of rate $k$ for one unit against input and
loss, then require ten counted fuel arrivals of rate one, each
before loss and a timeout $k$. With constructor survival during
exposure the common probability multiplier for reaching the
filled decision state is
\[
 B=e^{-d_C}F(k,1+d_C,1)F(1,d_C,k)^{10}.
\]
It is independent of orientation and report and tends to one.
The three policies share the same fallback and executed costs
on failed entry. On a completed silent entry all keep the
incumbent without updating. On a productive entry the posterior
probability of a matched spare is $p=u_H/(u_H+u_L)$.

After entry take three unit windows, for the paid write or matched
idle, promotion or retention, then service. The write incurs an
additional independent survival factor $e^{-d_C}$. Replacement
disconnects the old route and requires docking by timeout with
probability $u_H$. An unresolved catalytic demand is lethal
at the service deadline. The mandatory repair window follows
service and counts constructor loss once. Write
\[
 A_y=e^{-2d_C}F(50,1,2)F(5+y,1,2),\quad
 v_s=p u_H+(1-p)u_L,\quad v_o=p u_L+(1-p)u_H .
\]
Conditional on productive entry, survival through the terminal
checks under hold, CR alone and AFM with CR is respectively
\[
 e^{-3d_C}v_o A_0,\qquad
 e^{-3d_C}u_H v_s A_0,\qquad
 e^{-4d_C}u_H v_s A_z .
\]
The common work reserve keeps every required clock enabled.
The limits as $k\to\infty$ are $0,a,b$, with
$a=F(50,1,2)F(5,1,2)>.80$ and
$b=F(50,1,2)F(5+z,1,2)>a$. From the loaded assay, the
difference between the last two values is multiplied by
$B(u_H+u_L)/2>0$. Silence contributes the same term to
both, tending to $a/2$, and the common failed-entry mass
vanishes. Thus their full values tend to $a$ and $(a+b)/2$.
An uninformed choice of orientation with unchanged actuator
has limiting upper bound $a/2$. These comparisons hold with
strict gaps at large finite $k$. At most 36 packets are spent
after entry and before scoring. Every surviving margin exceeds
$.85$, so at survival probability $S>.80$ each mean is at
least $1.85 S-1>0$.

For a finite calibration design take 20 forecast cells (the
four coordinates at baseline and at both signs of each of two
perturbations), four protected cells (the intact comparison,
fresh validation and two slope measurements), and three
productive-entry path cells for the three actions. Charge the
ablated control even when its outcome is deterministic.
Use the matched experimental law in each cell, including the
post-report law in the last three. Conditional trials require
actual entry, with positive probability. For independent
potential samples, choose a per-cell error allocation $\delta$
with $27\delta<1$. The bounded-mark radii shrink to zero, so
a finite sample count gives positive simultaneous coverage
probability and enough precision for the strict comparisons,
including fresh validation and the protected row's positive
slope. The signed protected slope uses the factor of two on
the hit probability. Use the survival and reserve bounds above
for the action margins. On coverage the combined action's
lower survival bound exceeds both competing upper bounds,
so \eqref{d:vtag:32f} selects it. Choose the numerical widths
with slack. Continuity of the finite kernels and the positive
entry probability allow the same finite design on an open
neighbourhood of the rates. The unchanged first coordinate
preserves the physical retention identity there.

Finally, a covered record must be obtainable on a funded path.
Reserve finite cells for the entire sample word, its rational
lookup table, scratch space and writes. Implement the preparation
and table construction by finitely many single-packet transfers,
including shell loading, sensing and disposal. Each transfer can
be followed by a two-packet read with monitor and three counted
refills. Use independent shells and isolate the focal latches
during these preparatory phases before demand. A supported
covered word has positive mass. Every required entry, guarded
instruction, read and refill on this finite path has positive
probability, including survival of the focal compartment during
each assay. This proves positive joint support without conditioning
the confidence level on successful acquisition.

On a productive success path with no stray inputs, the transaction
costs 32 packets and promotion and three services use four more,
leaving 1964. Clearing the current node costs eight, rebuilding
and erasing cost two, and the final read with monitor costs two.
Forty-eight counted arrivals restore the store to 2000.
Together with the two initial and ten entry refills these are
60 actual admissions. The promoted spare now holds the active
role and has the renewed apparatus and cleared trial registers.
The specified finite sequence has positive probability by the
competing races in \eqref{d:vtag:8}--\eqref{d:vtag:9}.
\end{proof}

The construction establishes one handoff with restoration of the apparatus. To accept a second revision, the successor must also pay for fresh tests. We next include those tests in the return law.

\section{How the next change is financed}\label{d:block:9}
After a successful replacement, the successor inherits the surviving records and resources together with the new setting. We derive the transition probabilities for this state and then allow the underlying law to change while the controller is acting. The lifetime error bound accounts for the probability of reaching each successive test.

\subsection{Using one assay to guide both handoff and learning}

A single observation of a staged candidate can tell the system which part to install and whether to change its repair rule. Both decisions draw on the same work store. We first keep the set of protected records fixed. Equations~\eqref{d:vtag:32m}--\eqref{d:vtag:32r} then allow the system to release a record when fresh evidence shows that it has become obsolete.

\begin{thm}[A common readout for material replacement and the AFM update]\label{loc:learning-main-7015}\label{d:rV57}
Fix the two physical regimes and catalyst types of
\eqref{d:vtag:10}--\eqref{d:vtag:13}. At a ready state the incumbent matches the
previous regime and internally stages the opposite type.
Independently on each challenge, the regime stays the same or flips with equal probability. Let $Z=1$ be the candidate's productive
assay mark. Its conditional probabilities are $u_H$
on a flip and $u_L$ on a stay, with
$0<u_L<u_H<1$. The reporting time is fixed. Any further eligibility condition for the productive entry, including survival and preparation, must contribute the same positive factor in the two modes, as in Lemma~\ref{d:rV58}. Otherwise use the full entry likelihoods in Bayes' formula. Here
\begin{equation}\label{d:vtag:32h}
p_+:=\Prob(\text{flip}\mid Z=1)
=\frac{u_H}{u_H+u_L}>\frac12.
\end{equation}
Let one indispensable repair pathway have rate
$r_2(e,\theta_2)=r_0+s_e\theta_2$ with
$s_0=1$, $s_1=-1$, and rational
$0<q<r_0$.
Before the challenge its parameter is
$\theta_2=s_{e_{\rm old}}q$. On a productive
stage mark a proposed AFM step changes it to
$\theta_2'=-s_{e_{\rm old}}q$. With independent
damage hazard $h_R>0$ and repair deadline $t_R$,
write $R_H=F(r_0+q,h_R,t_R)$ and
$R_L=F(r_0-q,h_R,t_R)$. As in the preceding example, failure to complete the indispensable repair by the deadline causes lethal damage. Conditional on the mark, the exact expected benefit of retuning from the same state for the \emph{second repair alone} is
\begin{equation}\label{d:vtag:32i}
\Delta_+=(2p_+-1)(R_H-R_L)
=\frac{u_H-u_L}{u_H+u_L}(R_H-R_L)>0.
\end{equation}
This benefit measures only the second repair. VCM also accounts for the rest of the system.
Use the \emph{complete} four-margin loss
\eqref{d:vtag:32e} from the work, constructor, and
both damage coordinates of \eqref{d:vtag:32af}.
Write $R(r,h_R,t)=F(r,h_R,t)$, $S(r,t)=R(r,h_R,t)+e^{-(r+h_R)t}$ and $A_\Delta(r)=2R(r,h_R,\Delta)
+\tfrac32e^{-(r+h_R)\Delta}$,
$C_\Delta=e^{-d_C\Delta}$, and
$S_1(\Delta)=R_1(\Delta)+U_1(\Delta)$.
For old orientation $s=s_{e_{\rm old}}$
define the posterior mixtures
$\bar S_2=p_+S(r_0-s\theta_2,\Delta)
+(1-p_+)S(r_0+s\theta_2,\Delta)$
and
$\bar A_2=p_+A_\Delta(r_0-s\theta_2)
+(1-p_+)A_\Delta(r_0+s\theta_2)$.
The exact post-mark baseline vector is
\begin{equation}\label{d:vtag:32ai}
\begin{split}
\bar F_{0,w}
&=p_+F_w(r_1,r_0-s\theta_2)
 +(1-p_+)F_w(r_1,r_0+s\theta_2),\\
\bar F_{0,c}&=2C_\Delta S_1\bar S_2-1,\\
\bar F_{0,d_1}&=C_\Delta A_\Delta(r_1)\bar S_2-1,\\
\bar F_{0,d_2}&=C_\Delta S_1\bar A_2-1 .
\end{split}
\end{equation}
Here $F_w(r_1,r_2)$ is the exact
work mean for the paid generator defined just after \eqref{d:vtag:32af},
including repair costs and subsequent fuel inputs. No coordinate is replaced by a
local repair probability. With the
weights from \eqref{d:vtag:32e} frozen, the true
and stored gradients are the
complete four-row expressions
\begin{equation}\label{d:vtag:32aj}
g_j^\star
=-\!\!\sum_{k\in\{w,c,d_1,d_2\}}
\omega_k\partial_{\theta_j}\bar F_{0,k},
\qquad
\widehat g_j
=-\!\!\sum_{k\in\{w,c,d_1,d_2\}}
\omega_k\widehat J_{k j}.
\end{equation}
Use the additive first repair coordinate of Lemma~\ref{d:rV54}. Choose $r_1>6h_R+3d_C$ and $r_0+q<6h_R+3d_C$.
For both orientations and the registered posterior cells with
$p_+\ge p_{\min}>1/2$, choose a large finite work capacity,
then a sufficiently short positive $\Delta$ and paid baseline
precision as in Lemma~\ref{d:rV54}. On the coverage event, these choices give $\omega_{d_1}=0$ and $\omega_w,\omega_c,\omega_{d_2}>0$,
with the second coefficient in \eqref{d:vtag:32aq} bounded
away from zero in magnitude. A wide baseline enclosure alone
need not give those weights. Equation~\eqref{d:vtag:32aq}
with the calibrated weights gives
$g_1^\star>0$ and
$\operatorname{sign}(g_2^\star)=s$.
If the paid derivative bounds in \eqref{d:vtag:32ao} are smaller than the respective component magnitudes, the same signs hold for
$\widehat g_1,\widehat g_2$.
AFM receives the stored gradient of the full loss. The true gradient $g^\star$ remains unobserved by the controller.
The fraction of the squared norm of the stored gradient compatible with protection is
$\kappa=\widehat g_2^2/
(\widehat g_1^2+\widehat g_2^2)\in(0,1)$.
The projected AFM step with
$\alpha=2q/|\widehat g_2|$
reaches $-sq$ while preserving the
first protected coordinate. The controller pays for and certifies all four margin estimates and their physical transfer errors. A fixed transfer bias persists as the sample size increases.

For the full challenge, let $C_H,C_L\in(0,1)$
be the probabilities of the following joint event on a flip and a stay, respectively, conditional on the productive mark. Before the lethal deadline, the promoted opposite catalyst must complete the constitutive handoff and the independent first repair channel and constructor must survive. Let
$N_L,N_H\in(0,1)$ be the corresponding no-promotion
continuation probabilities, including first-channel
repair and constructor survival, on a flip and a stay. Choose one-shot independent catalytic and repair channels
conditional on the regime, with a finite reserve above
their maximum joint debit, so the common store does
not disable a channel on the compared paths. After
the observed mark, all three routes have the same finite time before the challenge begins at an externally fixed instant.

During this interval the combined route pays for AFM inference and writing, both of which take time. The other routes maintain the incumbent.
Their common positive baseline survival factor cancels from the pairwise inequalities. Retain it when computing absolute survival and margin floors. The write has an additional independent
physical survival factor $s_A\in(0,1]$ during this
window. The following catalytic and repair windows and
their lethal deadline are identical across routes. The combined AFM--CR route outperforms the otherwise identical CR-only
route from the same post-assay state exactly when
\begin{equation}\label{d:vtag:32j}
s_A\{p_+C_HR_H+(1-p_+)C_LR_L\}
>p_+C_HR_L+(1-p_+)C_LR_H.
\end{equation}
The proposed VCM gate's full comparison with no-op
additionally requires
\begin{equation}\label{d:vtag:32jp}
s_A\{p_+C_HR_H+(1-p_+)C_LR_L\}
>p_+N_LR_L+(1-p_+)N_HR_H.
\end{equation}
Both strict inequalities hold on a nonempty open set
of finite positive rates and positive write latency.
A separate
protected repair behaviour depending only on $\theta_1$
can remain exactly invariant under the AFM step, while
the proposed VCM gate verifies the physical benefit.
\end{thm}
\begin{proof}\label{loc:learning-main-7168}
Bayes' rule gives \eqref{d:vtag:32h}. A flip makes the old
parameter yield repair rate $r_0-q$ and the new
parameter yield $r_0+q$. A stay reverses those
outcomes. The posterior-weighted difference is
\eqref{d:vtag:32i}. Conditional independence of catalytic completion
and repair gives the three post-assay survival
probabilities in \eqref{d:vtag:32j}--\eqref{d:vtag:32jp}. The paid latency
factor applies only to the combined route. To see
that the strict region is nonempty, keep the repair parameters and positive deadlines fixed. Let the rates of promotion, rebuilding, disposal and closure increase so that both factors $\alpha_i$ in \eqref{d:vtag:11} tend to one. Use the
competing-race kinetics of \eqref{d:vtag:10}--\eqref{d:vtag:13} and a finite
lethal deadline. As the matched catalytic rate
grows, the mismatched rate tends to zero, and
constructor, apparatus and learning-latency hazards
tend to zero, the four catalytic continuation
probabilities tend to
$(C_H,C_L,N_L,N_H)=(R_1,0,0,R_1)$ and $s_A\to1$.
At the limiting catalytic factors and posterior $p$, the combined, CR-only and no-op survival values are $R_1pR_H$, $R_1pR_L$ and $R_1(1-p)R_H$, respectively, with the same positive first-repair probability $R_1$. Both gaps are strict for $p>1/2$ and $R_H>R_L$. Here $u_H\to1$ and $u_L\to0$, so $p_+\to1$ and the actual limits are $R_1R_H$, $R_1R_L$ and zero.
Continuity gives a neighbourhood with finite positive
rates, positive hazards, and positive write latency.

Admit the first pathway's protected-context
whole-system behaviour
$\Phi_p(\theta)=2C_RR_1(\theta_1)-1$,
where $C_R=e^{-d_Ct_R}$,
through the paid paired assay \eqref{d:vtag:32d} at $z_p$.
Its protected tangent kernel contains the
$\theta_2$ direction. In the current context both channels are indispensable, so the
post-mark physical VCM response is the
entire four-vector \eqref{d:vtag:32ai}, not the local
second-repair probability in \eqref{d:vtag:32i}.
Its complete frozen-weight gradient is
\eqref{d:vtag:32aj}. With the paid baseline precision and
rate and margin choices of Lemma~\ref{d:rV54},
\eqref{d:vtag:32aq} gives a positive first component and a second component of sign $s$. The paid four-row derivative
interval \eqref{d:vtag:32ao}, including its transfer
term, certifies the same signs for
$\widehat g$ in the matched-aliquot construction in Lemma~\ref{d:rV58}.

The stored first component
$\widehat g_1>0$ is retained
in the genuine same-state comparator
$d^0=-\alpha\widehat g$ but removed from the
persistent compatible step
$d=-\alpha\Pi\widehat g$. Thus
$\kappa=\widehat g_2^2/
(\widehat g_1^2+\widehat g_2^2)$ rather
than one. Set the comparator step size to
$\alpha=2q/|\widehat g_2|$. Check both segments against the declared trust ball and the admissible rate range. The longer segment has length $2q\sqrt{1+(\widehat g_1/\widehat g_2)^2}$. For a fixed posterior separation and sufficiently precise calibration, Lemma~\ref{d:rV54} bounds this ratio of components uniformly for small $q$, so reducing $q$ fits both segments. At the explicit detents below we can instead choose the radius to contain them. The stored affine
surrogate has $\overline L=0$ there,
and the protected behaviour has exactly
zero charge along $\theta_2$, so the
normalised reference fraction may be
one. AFM's comparator, projected
descent, and retention checks still
run. The nonzero full-output residual
\eqref{d:vtag:32ah} meets the finite endpoint requirements at both the current and protected addresses. Because the stored
current loss is affine in the full
two-output vector on this trust ball,
its frozen-shield comparator and
persistent-base decreases are exactly
\[
\Delta_t^0=\alpha
(\widehat g_1^2+\widehat g_2^2),
\qquad
\Delta_t^{\rm base}
=\alpha\widehat g_2^2
=2q|\widehat g_2|>0,
\qquad
\frac{\Delta_t^{\rm base}}{\Delta_t^0}
=\kappa.
\]
Thus the full VCM surrogate gives AFM a comparator from the same state and a projected update that strictly reduces the surrogate loss. A separate paid interval assesses the physical response and includes the error of the affine approximation.
With matched assays the controller can resolve the stored gradient signs and make the separately measured pathwise safety intervals narrower than the strict gaps in \eqref{d:vtag:32j}--\eqref{d:vtag:32jp}. Increasing the sample size does not remove a Taylor remainder at a fixed displacement.
We must also check the margins. For example, take
\eqref{d:vtag:38} with $p_+>.995$, matched catalytic success
above $.999$, the product of the other post-mark survival factors (including the common one) above $.995$, and the work reserve of Lemma~\ref{d:V:lem:funded}. On the flip contribution alone, survival exceeds $(.995)^2(.999)(.815)>.80$. Both repairs are latched on success and the work and constructor margins exceed $.85$, so every signed mean exceeds $1.85(.80)-1=.48$, as in Theorem~\ref{d:V:thm:step}. This also works for
nearby positive rates. Thus the proposed VCM
gate \eqref{d:vtag:32f} selects the combined bundle without
knowing the hidden regime. The reverse orientation
is symmetric.
\end{proof}

\par\Needspace{5\baselineskip}\noindent\textit{Learning the response to each action.}\enspace The decision above uses success probabilities conditional on an observed mark. The controller must learn these probabilities before it can rely on them. We include the cost of collecting the observations in the probability of reaching a ready state.

\begin{lem}[Learning action values and marks from finite observations]\label{loc:learning-main-7277}\label{d:rV58}
In the stationary two-regime construction,
the controller can obtain the conditional action-survival
intervals required for \eqref{d:vtag:32f} without observing the hidden
regime. For any positive strict gap in \eqref{d:vtag:32j}--\eqref{d:vtag:32jp}
there are finite protected-aliquot counts, finite work
capacity, and positive finite rates for which acquisition
completes before a finite deadline with positive
probability and the combined-action interval lies
strictly above each alternative on a positive-probability
calibration event. To authorise the corresponding write, the controller must also check the four lower bounds on the means, as in the preceding example. The protected $R_1$ record, repair-rate
derivatives, and stage-to-operation allowances can be
acquired during the same finite funded prefix.
\end{lem}
\begin{proof}\label{loc:learning-main-7293}
Before observing any coupon outcome, register three options for the controller. It can do nothing, use CR alone or combine AFM with CR.
For each bundle and old orientation, construct protected
aliquots with the same declared reaction generator and
work debit as the target operation. In a combined-action
coupon, the incumbent's own paid test actuator writes the
candidate AFM endpoint within the isolated aliquot. It
measures the action's physical effect without presuming
that AFM will certify the target
update. As in Lemma~\ref{d:rV34}, each aliquot is exposed during a distinct past challenge of the stationary process. The aliquot produces the observable stage mark $Z$ and a bounded physical continuation outcome without sampling a future regime.

The incumbent keeps operating during each test. The observable entry cell requires a productive mark $Z=1$ and survival through the common paid preparation.
Report at the fixed time $\tau$. Given survival of the independent staging hazard, the probability of a productive mark is $(u_H+u_L)/2$. For a concrete common preparation, start both coupon and target at the same positive work deficit with enough left to pay for either result. Loading alone creates a deficit. Prepay the monitors. Require no admitted input through $\tau$ for the qualifying cell, so the register remains below cap throughout. Until the first arrival, the input rate $\rho>0$ is constant, independent of the reaction. The probability of no arrival therefore contributes the same factor $e^{-\rho\tau}$ in either mode, even though the reaction time can depend on the mode. Require mode-independent preparation from the resulting common productive state, with success probability $c>0$, including the counted refill. The entry probability per loaded test is then $e^{-(h_T+\rho)\tau}(u_H+u_L)c/2$. Apply this same observable rule to the corresponding target decision. The common factors cancel in \eqref{d:vtag:32h}. For all other histories, retain the actual expenditure and fallback. An alternative with a different observable preparation must use its own conditional law. Perturb the response only after entry.
From this baseline the potential survival marks have
Bernoulli means given by the respective sides of
\eqref{d:vtag:32j}--\eqref{d:vtag:32jp} times the common
survival factor for the remaining prechallenge window.
The combined action also pays the factor $s_A$ already
in those expressions. Death of the test unit after entry counts as zero, even if a repair is still in progress. The target
uses the same observable baseline. Its own survival and
return enter the physical acquisition event separately.

Fix a simultaneous error budget $\eta\in(0,1/10)$ and
let $g>0$ be the smallest strict difference between
the combined bundle's actual full-survival probability
and either alternative, including that common factor.
Preassign opportunities to each of the six cells, using fresh independent challenges and local clocks. On the potential sequence, let $u$ denote the probability of entry into one cell and $Q$ its conditional report law. For $N$ opportunities, a fixed subset $A$ of entry positions of size at least $n$ and values $y_1,\ldots,y_n$ at the first $n$ entries, the joint mass is
\[
 u^{|A|}(1-u)^{N-|A|}\prod_{j=1}^n Q(y_j).
\]
Each remaining entry contributes its full mass after summation over outcomes. This proves independence for the potential reports selected by those positions. Requiring subsequent target survival or a favourable report would generally bias them. Hoeffding's inequality and a union bound over six cells give simultaneous radius
$a_n=\sqrt{\log(12/\eta)/(2n)}$ at this fixed count.
Choose finite $n$ with $4a_n<g$ and round outwards within the remaining slack. On coverage the lower
endpoint for the combined action then exceeds either
competing upper endpoint, since each endpoint differs
from its true mean by at most $2a_n$. The bound applies
when the counts are attained, with error measured over
all histories.

In this example, the matched test unit has the same post-mark
initial law, four-coordinate generator, repair
chemistry, work debits, and constructor-loss
clock as the future target decision at each
registered parameter. Thus its transfer
allowance is zero by Lemma~\ref{d:rV34}.
The six conditional continuation
means are directly identifiable from the marked
coupon outcomes even if the hidden regime-specific
rates are not. Retain their binomial intervals as
constraints on the finite enclosure of generators and posterior distributions.
The action gate may bound these observable functionals
without point-identifying the hidden rates.
Protected coupons at both
$\theta_1\pm h$ and $\theta_2\pm h$,
conditional on the same observable mark and on completing preparation alive in the specified cell, record
\emph{all four} physical margins
$(v_w,v_c,v_{d_1},v_{d_2})$, with failure set
to $(-1,-1,-1,-1)$.

Their signed four-row
streams give finite-difference intervals for
both required derivative coordinates under
\eqref{d:vtag:21c}. In particular, the work row includes
repair debits and post-debit fuel, the
constructor row includes global absorption,
and the first damage row includes absorption
through the other channel.
Measure the unperturbed baseline and its survival as well.
First resolve the strict margin inequalities determining
the shortfalls in \eqref{d:vtag:32e} at the chosen positive
$\Delta$. Their sum is bounded away from zero in a sufficiently small neighbourhood of the values in this example. Normalisation
and multiplication by urgency are continuous there, so
narrow baseline intervals preserve the strict gradient
gaps for the actual frozen weights. With those gaps,
choose $h>0$ small enough using the finite curvature
bound on the compact generator family. Then enlarge the
paid counts until the weighted error in
\eqref{d:vtag:32ao} is less than half the smaller sign
gap. Both observed intervals exclude zero on coverage.
The matched construction has $\beta_{kj}^{\pm}=0$.
With imperfect matching use \eqref{d:vtag:7c}--\eqref{d:vtag:7d}
and retain the physical error even as the counts increase.

Split a further $\eta$ among the baseline, derivative and
terminal margin statistics. Allocate another $\eta$ jointly
to the protected $R_1$ admission and frozen validation,
using fresh validation observations after freezing. The
positive normalised effect $C_RR_1$ and the strict AFM
validation margin in the high-success region allow finite
counts with positive lower bounds on coverage. Increase
individual counts as needed for these comparisons and any
additional width target, including $g/2$ for the measured
quantities. Reserve a final $\eta$ for count shortages.
Indeed, for each required conditional cell the success
probability $p$ of entry in its potential opportunities is
positive. For required count $l$ the shortage probability
in $m$ independent opportunities is
$\sum_{j=0}^{l-1}\binom mj p^j(1-p)^{m-j}$ for $m\ge l$.
It tends to zero, so a finite schedule suffices for all
cells. Unconditional paired observations need no thinning.
The union bound gives probability at least $1-4\eta>0$
for adequate counts and joint accuracy on the potential
streams. This calculation uses the fixed-count bound for
the six survival estimates and simultaneous bounds for
any statistics inspected at several counts.

We verify that the same lineage can realise these records,
as required by Lemma~\ref{d:rV11}. Before each new challenge
the test slot can be prepared for either old orientation.
Pay for an empty shell, the counted local fuel input, a copy of the incumbent and preparation of both stock registers at one unit each. Pay for the first local renewal of the copied constructor's apparatus before it copies a variant. For the opposite orientation use its local variant-copy and promotion channels, then pay the new constructor for a second local renewal. These reactions have positive rates in the two-type example. Use the paid actuator to write the corresponding old setting. Stage the alternative candidate, load the pocket, and obtain the registered starting stock, including the prescribed deficit after loading, with both reaction destinations available. All these operations precede the independent challenge. The independent fair draw gives the same
flip law relative to either prepared orientation. No
hidden label is used in preparation.

For any supported finite potential record sequence,
condition on its compatible challenge draws and local
outcomes. The incumbent's separate clocks still assign
positive probability to the required finite survival,
service and refill windows in each mode. In particular, service has positive rate for both matched and mismatched catalysts.
Even if a test unit fails, the target can record the failure, pay for disposal and free the slot. The next block
therefore starts with the retained record, an available
slot and funded access to the next preparation. Use the same $W$ during calibration and operation. Allow paid readouts and monitored refills between complete trials, preserving their recorded results. Every measured response keeps its original input clocks. Provide memory for the finite schedule and windows with slack for each required jump and instruction.

To make the order of choices explicit, fix the positive repair debits of Lemma~\ref{d:rV54}. Keep the rates for the short forecast and the bounds on their slopes fixed. At large $W$ take $\Delta=W^{-2}$ and difference step $h=W^{-2}$. The generator for this forecast and its first derivatives have bounded absolute row sums uniformly in $W$ because both the number of channels and their rates are bounded. The exponential series therefore gives uniform second-order remainders and a uniform third-derivative bound for the affine rates. The work shortfall coefficient stays positive because $2h_R+d_C>0$, and the second damage shortfall is bounded away from zero at leading order. Thus the leading sign margins in Lemma~\ref{d:rV54} are bounded below by positive multiples of $W^{-3}$ and $W^{-2}$ respectively. The normalised shortfall errors are $O(\Delta)$ for baseline errors at most $\Delta^2$. Thus the resulting gradient error and the difference bias are $O(W^{-4})$. With $W^{12}$ matched potential samples per required cell the bounded-mean radii are $O(W^{-6}\sqrt{\log W})$. Even after division by $h$ this is $o(W^{-3})$. Use finer outward rounding than these tolerances.

With the probe deficit fixed, the number of inputs needed after a productive mark is bounded independently of $W$. Keep the timed-test and preparation rates fixed. The potential experiment starts each opportunity with the paid shell already prepared. Its entry probability stays bounded away from zero, so a sufficiently large constant multiple of the requested counts gives the needed potential opportunities by the binomial tail bound. Preparing all the shells is a separate event. For each finite $W$, its probability is positive but may be very small. In this model each margin $v$ gives the integer $2(W+2)(v+1)$ between zero and $4(W+2)$. Even a full sum of $W^{12}$ such integers is at most $W^{14}$ for $W\ge8$, so the fixed list of sums and counts needs only $O(\log W)$ bits. Integer sums, products and outward divisions to this precision take at most a fixed power of $\log W$ elementary operations per observation. For large $W$, store $r_W=1/(W^5\lfloor\sqrt W\rfloor)$ as a conservative rational radius. Then $4r_W\le\Delta^2$ and $r_W/h+Ch^2/6+r_W=o(W^{-3})$, allowing a uniform third-derivative bound $C$ and final rounding error $r_W$. Use the specified fixed positive activation price and prepaid monitor with room for all inputs in each refill. Count the imported packets separately. At fixed instruction prices, the remaining controller debits between refills are bounded by a fixed power of $\log W$, hence fit inside $W$ for sufficiently large finite $W$. Choose the operating capacity and calibration sample size together, and allow enough time for the complete schedule. Each prescribed preparation and return has
positive conditional probability from the preceding
admissible endpoint. These are precisely the successive
support checks of Lemma~\ref{d:rV11}. Integrating over
the accurate potential event gives positive probability
of a live ready return with all the stated certificates.
The lower bound $1-4\eta$ concerns the potential samples
alone. Every aliquot construction, exposure, sensing,
AFM test write, arithmetic operation, and retained
table slot is charged in \eqref{d:vtag:2}--\eqref{d:vtag:2c}
and their matched-aliquot work,
material, and memory extensions
\eqref{d:vtag:21e}--\eqref{d:vtag:21h}. The controller pays to clear its temporary memory before returning to readiness. The complete sequence has positive probability but need not succeed on every attempt.

For the strict four-margin instance, record also
the four bounded terminal marks of every forced
bundle and split the calibration allocation over
these finitely many means. Taking their errors
below $.004$ by the same concentration bound
certifies \eqref{d:vtag:32f} on the productive branch. A
strict survival gap by itself certifies only
the survival comparison. Paired intact and ablated
whole-system $R_1$ coupons have normalised
mean difference $C_RR_1>0$, so sufficiently
many paid pairs establish the positive
admission score \eqref{d:vtag:32d}. For the separate AFM test, freeze the first record and choose $1-C_RR_1<\tau_{\rm risk}<1$. In this protected context the loss is the failure indicator. Choose a fresh validation count so the error of the upper bound on coverage, together with the permitted activation loss, is strictly below $\tau_{\rm risk}-(1-C_RR_1)$. In this example, commitment is immediate and activation incurs no loss. The protected row is nonzero. With $a=r_1+h_R$, differentiation gives $\partial_{r_1}R_1=h_R(1-e^{-a t_R})/a^2+r_1t_R e^{-a t_R}/a>0$. Pay for the write only after both tests pass. Nearby settings in both parameter coordinates supply the complete gradient interval used in \eqref{d:vtag:32e}. The physical curvature bound comes from the declared compact generator family.
\end{proof}

\par\Needspace{5\baselineskip}\noindent\textit{Returning with the same protected record.}\enspace A successful decision can change the stored traces and parameters even if the work store is full again. The next cycle starts from that actual state. We first derive the return law when the identity of the protected record stays fixed.

\begin{thm}[The return law for successive cycles]\label{loc:learning-main-7463}\label{d:rV59}
Throughout the cycles, AFM retains one paid,
protected record $\Phi_p=2C_RR_1-1$ and adds
no new record. AFM's declared recurrence governs
the updates to the finite metaplastic trace bank
and their cost. At every accepted update, the
system constructs and checks the two-node
full-output residual \eqref{d:vtag:32ah}.
A separate paid transaction erases the
current-only node at closure. Only the base
parameter $\theta_2$ changes. Give the compartment
a finite work capacity sufficient for all within-cycle
operations, and a positive fuel-input rate to refill
it. Each new hidden regime is independently sampled
with the declared equal prior.

A fixed controller protocol builds and tests the opposite
catalyst. After a productive mark it pays for the
VCM--AFM update, promotion, functional check, apparatus renewal, closure of the trial counters and replenishment of the work store.
The transient assay mark is erased at its positive cost.
The prior for the next challenge is again uniform because the regimes are drawn independently.
Route no current-cycle outcome to the separate
$\Phi_p$ admission context, so its staleness and
reopening statistics remain fixed while its
protected sensitivity remains active. Set the
calibration expiry to infinity under this stationary law. Later cycles need no fresh calibration coupon.
Before entering a ready state, the controller follows the finite paid path of Lemma~\ref{d:rV58}. With positive probability, this fills the tables for transfer, gradients and conditional survival under each action in both orientations. These intervals are narrow
enough to certify the strict gaps \eqref{d:vtag:32j}--\eqref{d:vtag:32jp} and
the AFM endpoint checks. Calibration uses protected aliquots and observed marks. The regime remains hidden. In a physically fixed-rate cell
\eqref{d:vtag:6a} uses only the time and completions
with both channels admissible, including counter space.
Pooled hidden-mode coupons use direct conditional
marked-outcome intervals. The independent repeated
challenge law and unchanged conditional experiments
allow the same tables throughout the declared horizon.

Let $\mathcal R_e$ be the set of ready states with the following properties. The active catalyst matches regime $e$, and $\theta_2=s_e q$. The apparatus has been restored and the trial counters cleared. Both damage stocks are recoverable at $d_1=d_2=1$, below the thresholds $D_1=D_2=2$. The test unit has been disposed of, leaving $\mathsf T=\varnothing$. The controller has paid to refill the work store to $w=W$, with $W$ sufficient for the next bundle. It retains the $\Phi_p$ record and the fixed certified calibration tables. Memory occupancy stays within capacity and all temporary slots have been cleared at the stated cost. The protected node has bounded coefficient $s_p=P-\theta$ and the current node has been erased, so $s_c=0$. The AFM traces retain their stored, bounded values. They are initialised to zero only when the controller first pays to commit the record.

Declare AFM's
policy family to contain one rank-one policy
with fixed trace weights. The protected
sketch has one nonzero row
$\widehat b(1,0)$, where $\widehat b>0$
is a paid finite-difference estimate
whose interval covers the true
$2C_RR_1'(\theta_1)>0$. The second coordinate is exactly zero because the registered actuator in the protected context depends only on the first coordinate. This zero is structural and requires no numerical estimation. With the
paid surrogate gradient certified against
\eqref{d:vtag:32aj}, AFM's actual
importance signal \citep{adaptAFM} is
\begin{equation}\label{d:vtag:32ak}
\chi_t=\min\!\left\{1,
 \frac{\widehat b^2\widehat g_{1,t}^2}{1+\widehat g_{1,t}^2+\widehat g_{2,t}^2}
\right\}>0
\quad\text{on every productive joint update}.
\end{equation}
On the finite certified ready class, the
paid row and gradient intervals give
$\widehat b\ge b_{\min}>0$,
$|\widehat g_1|\ge\gamma_{\min}>0$,
and $\|\widehat g\|\le G_{\max}<\infty$.
Consequently every productive update has
\[
\chi_t\ge
\min\!\left\{1,\,
\frac{b_{\min}^2\gamma_{\min}^2}{1+G_{\max}^2}
\right\}>0 .
\]
The AFM exponential moving average recurrence \citep{adaptAFM}
updates each trace by
$z_{t+1}^{(k)}=(1-\rho_k)z_t^{(k)}
+\rho_k\chi_t$. It is not reset at a
ready return. Each trace remains in $[0,1]$.
Because every predicted record weight is
positive and the sole protected covariance
has range $\operatorname{span}(1,0)$,
the rank-one projector remains
$Q=\operatorname{diag}(1,0)$ for every
admitted trace state, even though the traces
are generally nonzero. A fixed-precision
implementation pays for its $K$ trace
registers and outward rounding. The
rank-one projector is exactly the same
for every represented value in $[0,1]$.
The exact AFM exponential moving average is the mathematical
reference. A rounded physical register
does not inherit AFM's trace-approximation
or allocation-regret theorems, which are
not used here.

In particular, an outward enclosure for one update from a stored trace is a statement about that input. To compare with the unrounded trajectory, one must also propagate the accumulated trace error through each recurrence. Only the rank and the positive represented weight are used below.

The selected projector is therefore the same throughout the bounded range of rounded traces. The traces need neither remain zero nor be reset between cycles.
Define $J_D$ as the full hybrid first-return kernel
of \eqref{d:vtag:8}, restricted to paths with both an AFM retune
and a same-lineage CR handoff before the finite
deadline $D$. Then for every integer $n\ge1$,
\begin{equation}\label{d:vtag:32k}
\Prob_\mu\{\text{the first $n$ ready-state
returns are joint successes}\}
=\mu J_D^n\mathbf1 .
\end{equation}
For the symmetric positive-rate choices with
the complete certified gate above, both alternating entries
$J_D(x_e,\mathcal R_{1-e})$ are positive.
Score the productive assay by its own timed race probability
$u_H$ from \eqref{d:vtag:10}. It is conditional on a flip and
on no holding loss or fuel input during the assay, as in
Lemma~\ref{d:rV58}. Exclude that race from the $L$ remaining
prescribed jumps, each with rate at least $r_*>0$ and its own
slot of width $\delta>0$. Let $R^*<\infty$ bound the total
exit rate throughout each slot, including the desired jump.
Let $T_w$ denote the total duration of all fixed waits, including the assay duration
$\tau$. Use the same $R^*$ to bound the intensity of events
that must be absent in those waits. During the assay this
includes holding loss and input, with the productive and waste
clocks already accounted for in $u_H$.

Assign each paid AFM write, erasure, trial close, sensing
and computation step to the jump list or the fixed waits
according to its duration law. Charge every executed
instruction in \eqref{d:vtag:2b}. For $D\ge L\delta+T_w$
each entry has the lower bound
\begin{equation}\label{d:vtag:32l}
J_D(x_e,\mathcal R_{1-e})
\ge \tfrac12 u_H
(r_*\delta e^{-R^*\delta})^L
e^{-R^*T_w}>0.
\end{equation}
The prescribed path includes the productive assay, paid AFM
writes, promotion, renewal, temporary memory erasure, trial
closure and fuel refill. Thus every
finite number of joint cycles has positive
probability without an assumed renewal
factor or uncharged reset.
\end{thm}
\begin{proof}\label{loc:learning-main-7632}
Augment the state by controller phase and elapsed
assay time, retaining all other clock variables needed for restart. The finite jumps with independent clocks and deterministic phase boundaries give a strong Markov process under this fixed policy. Restricting its first-return distribution
to the declared joint-success event gives $J_D$.
The strong Markov property at successive ready
arrivals proves \eqref{d:vtag:32k} for the stated consecutive
event as in \eqref{d:vtag:9}. For a cycle from
$\mathcal R_e$ to $\mathcal R_{1-e}$, prescribe a
flip of the independent hidden regime, the
productive assay result, the paid retune certified
by \eqref{d:vtag:32j}--\eqref{d:vtag:32jp}, the actual role-switch reaction,
post-promotion function, successor apparatus
renewal, trial-counter erasure, paid
clearing of temporary memory,
enough admitted
fuel jumps to restore the full
store $w=W$, and the ordinary
nonlethal damage jumps that return repaired stocks
from zero to one.

Every required
jump is enabled on this path and has positive
rate. The controller uses only its recorded mark.
The flip has probability $1/2$. In the assay window the load
creates a work deficit, so the input rate up to the first
arrival is $\rho$. Conditional on the flip, the required
joint probability is $u_H e^{-(h_T+\rho)\tau}$ by the
independent clocks. With $R^*\ge h_T+\rho$, the factor
$e^{-R^*T_w}$ covers this quiet interval and the other fixed
waits. Each remaining prescribed jump occurs alone in its
slot with conditional probability at least
$r_*\delta e^{-R^*\delta}$, by integrating its intensity against the bound on the probability of no other jump before or after it.
Multiplying in chronological order proves \eqref{d:vtag:32l}.
At the protected address the residual changes from $P-\theta$ to $P-\theta-d$, so the full protected output remains $P$ after the update. The current node is erased only after serving the comparator. The successful path changes the catalyst and $\theta_2$ together, carries the updated trace and valid table forward, retains the independent $R_1$ record, and
returns to a physically funded ready state of
the opposite orientation. The reverse path is
symmetric. Kernel composition proves the final
assertion. The probability may decay with $n$.
\end{proof}

\par\Needspace{5\baselineskip}\noindent\textit{Changes during a single operation.}\enspace If a regime changes between measurement and action, it can alter both the predicted survival probability and the gradient used to select the action. We bound these two effects before studying another return.

\begin{lem}[Finite switch-rate bounds for values and sensitivities]\label{loc:learning-main-7674}\label{d:rV60}
Let $Q_a(\theta)=Q_0(\theta)+aB$ be a
finite killed subgenerator on the augmented
physical and controller state, where $B$ is
independent of an intervention coordinate
$\theta$, $a\ge0$, and both $e^{tQ_a}$ and
$e^{tQ_0}$ are substochastic for $0\le t\le D$.
Assume $Q_0$ is differentiable in $\theta$ with bounded derivative
on the registered compact intervention range. Put $C_B=\|B\|_{\infty\to\infty}$ and
$C_\theta=\sup_\theta
\|\partial_\theta Q_0(\theta)\|_{\infty\to\infty}$
on the registered compact intervention range.
Then
\begin{equation}\label{d:vtag:32ab}
\begin{split}
\|e^{tQ_a}-e^{tQ_0}\|_{\infty\to\infty}
&\le aC_Bt,\\
\|\partial_\theta e^{tQ_a}
-\partial_\theta e^{tQ_0}\|_{\infty\to\infty}
&\le aC_BC_\theta t^2,\\
\|\partial_\theta e^{tQ_a}\|_{\infty\to\infty}
&\le C_\theta t .
\end{split}
\end{equation}
The same bounds apply to an event numerator
or denominator formed by left and right
multiplication by probability rows and
substochastic event projections independent
of $a$ and $\theta$. Suppose
$P_0$ is such an event denominator with
$P_0\ge p>0$, $0\le N_j\le P_j$ are the
corresponding joint outcome numerators
for $j\in\{0,a\}$, and
$\epsilon=aC_BD<p/2$.
Writing $F_j=N_j/P_j$, one has
\begin{equation}\label{d:vtag:32ac}
|F_a-F_0|\le \frac{4\epsilon}{p},
\qquad
|\partial_\theta F_a-\partial_\theta F_0|
\le \frac{4\delta}{p}
     +\frac{12G\epsilon}{p^2},
\quad
\delta=aC_BC_\theta D^2,\quad
G=C_\theta D .
\end{equation}
For finitely many deterministic phases with
$a$- and $\theta$-independent boundary kernels,
the same bounds hold with $D$ the total elapsed
time and $C_B,C_\theta$ the uniform phasewise
operator bounds, by the nonautonomous Duhamel
identity. The same quotient argument applies when the declared lower bounds on event probabilities are positive.
Any parameter-dependent boundary kernel needs
its own derivative and switch-error allowance.
No derivative of a sampled jump path is used.
\end{lem}
\begin{proof}\label{loc:learning-main-7729}
Duhamel's identity gives
$e^{tQ_a}-e^{tQ_0}
=a\int_0^t e^{sQ_a}B e^{(t-s)Q_0}\,ds$.
Substochastic contraction proves the first
bound. The finite-matrix derivative identity
$\partial_\theta e^{tQ_j}
=\int_0^t e^{sQ_j}
(\partial_\theta Q_0)e^{(t-s)Q_j}\,ds$
proves the third. Subtract the two derivative
integrals and use the first bound on the left
factor over time $s$ and on the right factor
over time $t-s$. Their combined integral is
$aC_BC_\theta\int_0^t[s+(t-s)]\,ds
=aC_BC_\theta t^2$, proving the second.
Event projections preserve these norm bounds.
For the quotient, $P_a\ge p-\epsilon>p/2$,
$|N_a-N_0|,|P_a-P_0|\le\epsilon$,
$|N_a'-N_0'|,|P_a'-P_0'|\le\delta$, and
$|N_j'|,|P_j'|\le G$. First use
$F_a-F_0=(N_a-N_0-F_0(P_a-P_0))/P_a$
and $0\le F_j\le1$ to get $|F_a-F_0|\le4\epsilon/p$.
Now write $F_j'=(N_j'-F_jP_j')/P_j$.
Since $|F_0'|\le2G/p$, the identity
\[
 P_a(F_a'-F_0')=(N_a'-N_0')-F_a(P_a'-P_0')
 -(F_a-F_0)P_0'-F_0'(P_a-P_0)
\]
bounds the right side by $2\delta+6G\epsilon/p$. Divide by $P_a>p/2$ to obtain \eqref{d:vtag:32ac}.
For finitely many deterministic phases, the
forward evolution operators remain
substochastic contractions. Insert the
phasewise generators into the nonautonomous
Duhamel and derivative identities. The same
integrals over $0\le s\le t\le D$ give the
displayed $D$ and $D^2$ bounds. A boundary
kernel independent of both parameters is
a contraction and does not change them. Apply these estimates to fixed registered policies before selecting among them. For signed scores $2F-1$, double both quotient errors.
\end{proof}

\begin{lem}[Stability of the VCM weights and the full gradient]\label{loc:learning-main-7766}\label{d:rV61}
Consider two paid VCM tables, indexed $0,a$,
on the same observed current viability state
and the four coordinates of \eqref{d:vtag:32c}. Let their true baseline mean vectors and probabilities of pathwise survival be $F^0,F^a$ and $S^0,S^a$.
Intersect survival enclosures with $[0,1]$. Measure the following calibration errors from the true value to the endpoint, allowing twice a symmetric sampling radius on coverage. Suppose each paid lower mean endpoint is
within $\varepsilon_F^{\rm cal}$ of its
true mean and each paid lower survival
endpoint is within $\varepsilon_S^{\rm cal}$
of its true survival. Suppose physical
switch perturbation bounds give
$\max_k|F_k^a-F_k^0|\le
\varepsilon_F^{\rm sw}$ and
$|S^a-S^0|\le\varepsilon_S^{\rm sw}$.
Put
\[
\varepsilon_q=
4(\varepsilon_F^{\rm sw}
+2\varepsilon_F^{\rm cal}),\qquad
\varepsilon_u=\varepsilon_S^{\rm sw}
+2\varepsilon_S^{\rm cal}.
\]
If the zero-switch shortfall sum
$Q_0=\sum_k[v_k-\underline F^0_k]_+$
is at least $q_{\min}>0$ and
$\varepsilon_q<q_{\min}/2$, then
the actual frozen weights of \eqref{d:vtag:32e}
satisfy
\begin{equation}\label{d:vtag:32an}
\|\omega^a-\omega^0\|_1
\le\varepsilon_u+
\frac{4\varepsilon_q}{q_{\min}}.
\end{equation}
If also $\max_{kj}|J^a_{kj}-J^0_{kj}|
\le\varepsilon_J$ and
$\max_{kj}|J^0_{kj}|\le J_{\max}$,
their \emph{complete} physical-loss
gradients satisfy, componentwise,
\begin{equation}\label{d:vtag:32anp}
|g_j^a-g_j^0|
\le\varepsilon_J+
J_{\max}\left(\varepsilon_u+
\frac{4\varepsilon_q}{q_{\min}}\right).
\end{equation}
The finite switched generator gives
$\varepsilon_F^{\rm sw},
\varepsilon_S^{\rm sw},
\varepsilon_J\to0$ as $a\downarrow0$
through \eqref{d:vtag:32ab}--\eqref{d:vtag:32ac}, including
the work, constructor, and both
damage rows. The paid calibration
widths remain separate and may be
made small by the matched-aliquot protocol in this construction.
\end{lem}
\begin{proof}\label{loc:learning-main-7822}
The map $x\mapsto[x]_+$ is
one-Lipschitz. Thus each paid
shortfall changes by at most
$\varepsilon_F^{\rm sw}
+2\varepsilon_F^{\rm cal}$,
and $\|q^a-q^0\|_1\le\varepsilon_q$.
The new sum $Q_a$ is at least
$q_{\min}-\varepsilon_q>q_{\min}/2$.
For nonnegative vectors with
positive sums,
\[
\left\|\frac{q^a}{Q_a}
-\frac{q^0}{Q_0}\right\|_1
\le \frac{2\|q^a-q^0\|_1}{Q_a}
\le \frac{4\varepsilon_q}{q_{\min}}.
\]
The urgency multiplier
$u=1-\underline S(H)$ changes
by at most $\varepsilon_u$ and
lies in $[0,1]$. Multiplying
the normalised shortfalls proves
\eqref{d:vtag:32an}. Finally write
$g^a=-{J^a}^{T}\omega^a$
and $g^0=-{J^0}^{T}\omega^0$,
add and subtract
$\bigl(J^0\bigr)^{T}\omega^a$,
and use $\|\omega^a\|_1\le1$
to obtain \eqref{d:vtag:32anp}. No derivative
of the positive-part weight rule
is assumed at an urgency boundary.
\end{proof}

\begin{thm}[Repeated returns when the hidden mode can change during a cycle]\label{loc:learning-main-7855}\label{d:rV62}
Consider the finite two-orientation model of
\eqref{d:vtag:32j}--\eqref{d:vtag:32l}, with its strict action and AFM
comparison margins and its paid calibration
protocol. In each cycle, retain the
independently sampled next challenge mode, then
add an independent unannounced mode-flip clock
of rate $a>0$ during the attempt. A flip changes
the hidden reaction law without an instantaneous
physical-state reset ($M=I$) and supplies no label
to the controller. Insert a fixed pre-assay
waiting phase of length $\delta_f>0$ with its
maintenance and sensing-readiness debits charged
and no mode observation. Choose its finite
duration short enough to preserve the strict
zero-flip comparisons. The deadline $D$
includes this phase.

The controller registers the
physical uncertainty $0\le a\le a_{\max}$,
propagates the corresponding set of joint killed
generators \eqref{d:vtag:17l}, and charges the arithmetic and
memory needed for that wider enclosure. Its
protected coupons and target use the same
switched-law generator. Each protected coupon is exposed during a distinct past challenge cycle, with that
cycle's realised hidden draw and flip
clock. Independent stationary cycles
supply independent potential coupon
sequences. The later target cycle has
its own unobserved draw and clock.
A finite number of paid observations therefore suffices to calibrate the marked action values under the switching law. The proof couples this law to the zero-flip law until the first extra flip.

One can choose a finite $a_{\max}>0$,
a finite positive reserve and finite positive computation rates for which
the proposed VCM gate and AFM checks still
authorise the same marked combined action on
the productive branch. Let $c_0$ denote the
positive right side of the path bound \eqref{d:vtag:32l}
for this augmented paid protocol evaluated
with the extra flip rate set to zero. Its
required jump count $L$, waiting time $T_w$,
and bounds $r_*,R^*$ account for the pre-assay wait and all additional operations. Bound the total quiet-wait hazards in both modes. If scripts differ, take the minimum of their complete lower bounds. These include computing enclosures, reading and maintaining the tables, writing and checking the full AFM output at the endpoint, erasing the current node, updating traces and replenishing work.

Choose $r_*$ and $R^*$ uniformly
over the finite ready
class obtained by storing calibration endpoints
and recurrent traces at finite precision,
and admitting only the
declared work and stock ranges and tables whose
certified action gaps exceed a fixed positive
registered margin. Restrict the
joint first-return kernel $J_D^{(a)}$ to the
same two full ready classes $\mathcal R_0,\mathcal
R_1$, counting only paths with both a certified
AFM retune and CR handoff. These classes contain the finite, valid calibration record acquired at a cost under the switching law. Reaching one from a pre-calibration
state has the separate positive probability
established by the coupon acquisition argument.
Then for each
$e\in\{0,1\}$, $x\in\mathcal R_e$, and
$0<a\le a_{\max}$,
\begin{equation}\label{d:vtag:32aa}
J_D^{(a)}(x,\mathcal R_{1-e})
\ge e^{-aD}c_0>0,\qquad
\Prob_\mu(N\ge n)\ge
(e^{-a_{\max}D}c_0)^n
\quad(n\ge1)
\end{equation}
for every initial law $\mu$ on these ready
states under the stationary full-state policy.
Let $E_{\rm flip}$ be the event that the
next challenge initially leaves the hidden
mode equal to the old catalyst, exactly one
unannounced extra flip occurs in the pre-assay
waiting phase, no later extra flip occurs
before the ready return, and the productive mark then leads to a certified AFM retune
and CR handoff. The same policy satisfies
\begin{equation}\label{d:vtag:32ae}
\Prob_x(E_{\rm flip},\,
X_{\tau_{\mathcal R}^+}\in\mathcal R_{1-e})
\ge a\delta_f e^{-aD}c_0>0
\quad(x\in\mathcal R_e).
\end{equation}
This event is disjoint from the no-extra-flip
subset used in \eqref{d:vtag:32aa}, and shows that the same individual can pay for and complete both corrections after an unannounced change in the law.
The switch law has positive probability of two
or more unannounced flips during a cycle. The first bound counts only successful paths without an extra flip. It does not assert correction after every
realised flip.
\end{thm}
\begin{proof}\label{loc:learning-main-7962}
Couple the augmented process to the original
joint process using identical chemistry, marks,
work debits, and challenge draws until the first
extra flip. This comparison is first made for
each fixed registered action tree. The
data-dependent gate is applied only after its
robust branch comparisons are certified.
For every fixed action tree over a finite horizon, the unnormalised probability of any event differs from the
zero-flip value by at most
$1-e^{-a_{\max}D}\le a_{\max}D$.
The productive-entry event, including all paid qualification steps, has strictly positive zero-flip probability in both orientations. Let $p_Z>0$ be a common lower bound over the finite ready class and all registered cells requiring such entry.

For $a_{\max}D<p_Z/2$, its conditional action
values differ by at most
$4a_{\max}D/p_Z$. Write each conditional value
as an outcome numerator divided by the mark
probability, bound the changes in the numerator and denominator by the coupling error, and use the denominator
lower bound $p_Z/2$. This conservative bound covers selection by survival as well as the hidden switch. Apply it to each
finite registered action. A signed vital-margin
observable bounded in absolute value by $M$
has unnormalised coupling error at most
$2M a_{\max}D$ and a corresponding conditional
bound obtained by the same denominator argument.

The protected first-channel
whole-system behaviour $\Phi_p$ is physically
unchanged. Its rank-one projector remains
the first-coordinate projector for every
recurrent trace value by \eqref{d:vtag:32ak}. The checks on the second channel's scalar gradient and physical gain use derivatives of the same finite
marked kernels. Choose sufficiently high finite rates for the extra enclosure operations and a finite reserve with a positive surplus. The additional latency and cost must preserve the strict comparisons in the absence of extra flips and enter the path constant $c_0$. Let $g_V>0$ be the smallest
zero-flip normalised strict action or vital-margin
gap used by the gate over the two ready
orientations, and let $g_\nabla>0$ be the
smallest strict \emph{physical full-loss
gradient sign} margin after the exact AFM identities are imposed. These
minima exist because the registered tests and
ready states are finite.

For the augmented
finite program, compute the full-period
switch perturbation bounds in \eqref{d:vtag:32ab}--\eqref{d:vtag:32ac}
and call them $\epsilon_{\rm sw}(a)$
and $\delta_{\rm sw}(a)$, with finite uniform
derivative bound $G_{\rm sw}$. They tend to
zero with $a$. Use \eqref{d:vtag:32ac}, converting
normalised $[0,1]$ marks back to
$[-1,1]$ physical margins, to take
$\varepsilon_F^{\rm sw}(a)=
8\epsilon_{\rm sw}(a)/p_Z$
for all four conditional baseline means
and $\varepsilon_S^{\rm sw}(a)=
4\epsilon_{\rm sw}(a)/p_Z$
for pathwise survival. Put
\[
\varepsilon_J(a)=
\frac{8\delta_{\rm sw}(a)}{p_Z}
+\frac{24G_{\rm sw}\epsilon_{\rm sw}(a)}{p_Z^2}.
\]
Choose paid calibration widths
$\varepsilon_F^{\rm cal},
\varepsilon_S^{\rm cal}$ and
four-row gradient assay error
$\varepsilon_{\rm assay}$
from \eqref{d:vtag:21c} and \eqref{d:vtag:32ao}.
The strict zero-switch urgency
coefficients \eqref{d:vtag:32ag} give a
$q_{\min}>0$ for the four-coordinate
shortfall sum on the finite ready
class after those widths are chosen
small. Let $J_{\max}$ bound its
finite physical Jacobian. Form
$\varepsilon_q,\varepsilon_u$
as in \eqref{d:vtag:32an}. A sufficient explicit
choice is one for which all marked
denominators stay above $p_Z/2$,
$\varepsilon_q<q_{\min}/2$, and
\begin{equation}\label{d:vtag:32ad}
\begin{gathered}
2\max\{\varepsilon_F^{\rm sw}(a_{\max})
+2\varepsilon_F^{\rm cal},
\varepsilon_S^{\rm sw}(a_{\max})
+2\varepsilon_S^{\rm cal}\}
< \frac{g_V}{2},\\
\varepsilon_J(a_{\max})
+J_{\max}\left(\varepsilon_u+
\frac{4\varepsilon_q}{q_{\min}}\right)
+\varepsilon_{\rm assay}
< \frac{g_\nabla}{2}.
\end{gathered}
\end{equation}
Each action gap involves at most two conditional
values, which explains the doubled
first bound. The second bound uses
\eqref{d:vtag:32anp} to propagate \emph{both} the
four-row Jacobian change and the
change in VCM's recomputed weights.
\eqref{d:vtag:32ao} then propagates paid assay
error into AFM's stored gradient.
Other finite strict AFM comparator,
retention, and endpoint checks receive
their corresponding outward
perturbation allowances.
Choose $a_{\max}>0$ small enough to satisfy
\eqref{d:vtag:32ad} after those operations are included.
Under the actual law with positive $a$, the protected coupons of Lemma~\ref{d:rV58} are exposed during distinct past challenge cycles. The stationary
initial-mode draws and independent
within-cycle flip increments give
independent potential bounded marked
outcomes under that law.

Target survival
and funded ready returns through this
finite acquisition prefix are counted,
as in the unswitched construction.
The coupling bound gives productive-mark
probability at least $p_Z/2$ in each of the
finitely many registered assay cells.
To seek $n$ productive marks per cell, complete $N\ge4n/p_Z$ past
coupon attempts per cell. A binomial lower-tail
bound gives probability at most
$\exp(-Np_Z/16)\le e^{-n/4}$
that one cell produces fewer than $n$
marks. Multiplying by the finite number of cells bounds the probability of a shortage in any cell. On the potential sequence use
the first $n$ productive entries of each cell. The fixed-count
bound for marks in $[0,1]$ has radius
$\sqrt{\log(2m/\eta)/(2n)}$ for $m$ registered
statistics at budget $\eta$, counting all coordinates even when measured on the same exposure. Double this radius for signed marks in $[-1,1]$. The coverage claim concerns potential outcomes. To establish positive support of acquisition, intersect it with actual completion and survival as in Lemma~\ref{d:rV58}.

For a derivative
row, use the existing two-sided finite
difference \eqref{d:vtag:21c}, first choosing a positive step small enough to meet the declared bound on curvature bias and then taking $n$ large enough
that its sampling term divided by that step
fits the remaining gradient margin.
Sufficiently large finite counts and a positive productive-mark
probability make the action, gradient, and
transfer intervals narrower than the remaining
strict margin on a positive-probability funded
calibration event. Keep those finite-precision
tables fixed under the stationary switch law.
Finite precision, positive operation rates,
and sufficient finite work and slot reserve
make these computations admissible. The gate
therefore remains certified for every admitted
$a$ without observing the mode.

On the prescribed successful path defining $c_0$, require no extra flip before the
ready return. At a given return time $t\le D$ its path mass is multiplied by $e^{-at}\ge e^{-aD}$. All original
chemistry and paid transitions on that path
retain their rates. This proves the first
inequality in \eqref{d:vtag:32aa}. Each return on this prescribed path lands in the opposite funded ready class with the same finite controller and the protected record intact.
For \eqref{d:vtag:32ae}, prescribe the old-mode challenge
draw, which also has probability $1/2$.
During the fixed pre-assay wait, prescribe no
physical reaction, exactly one extra hidden
flip, and no further flip until return.

The clock contribution is
$\int_0^{\delta_f}a e^{-as}e^{-a(D-s)}\,ds
=a\delta_f e^{-aD}$. Using the entire
deadline in the final factor is conservative.
Because $M=I$ and no physical reaction
occurred during the wait, the state at assay
start is the same as on the original
opposite-mode challenge path, including the
paid waiting debit. The productive mark, guarded AFM retuning, promotion, functional
check, renewal, and refill therefore have
the same lower path factor used in $c_0$.
The controller observes the mark but never the flip. This proves \eqref{d:vtag:32ae}.
The strong Markov property and the rowwise
bound give the second inequality in \eqref{d:vtag:32aa} by \eqref{d:vtag:32z}.
The independent positive-rate clock can flip
twice before $D$ with positive probability,
although such paths need not contribute to
the lower bound.
\end{proof}

\par\Needspace{5\baselineskip}\noindent\textit{Replacing an obsolete record.}\enspace Retaining the same protected record is useful while its underlying response remains appropriate. A reversal can invalidate one response while leaving another indispensable. The paired test must distinguish the two before either record is released.

\begin{thm}[Selective record turnover on an unannounced reversal]\label{loc:learning-main-8170}\label{d:rV63}
Extend the two-regime process of \eqref{d:vtag:32k} and \eqref{d:vtag:32aa}, allowing the independent within-cycle switch rate $a\ge0$. Add one AFM record for the second repair channel.
At a ready state in regime $e$, the active catalyst
matches $e$, $\theta_2=s_e q$, and two distinct
observable physical channel signatures $z_1,z_2$
route evidence for the stable first repair and the
regime-sensitive second repair. Neither signature
reports $e$. At $z_1$ the second channel is
physically latched safe. At $z_2$ the first
channel is latched safe. At commitment
the current catalyst type $c_{\rm commit}$
is observable to the incumbent and
matches the then-current regime on
the declared ready set. Write
$s_{c_{\rm commit}}\in\{-1,1\}$
for its known orientation sign.
Freeze the
AFM readout for the second record as
$\psi_{2,\mathrm{old}}(y)
=2C_RF(r_0+s_{c_{\rm commit}}y_2,
h_R,t_R)-1$ on its deployed
protected output at $z_2$.

The first record's corresponding
map is $2C_RR_1(y_1)-1$.
At commitment these are the physical whole-system
margins for the registered mode held through
the exposure, with separately paid preparation
and sensing. They stay frozen. When the mode
can change during exposure, the forward
prediction uses the switched probability derived
below. The two AFM records have independent
nonzero sensitivity rows along $\theta_1$ and
$\theta_2$. A singleton rank-two policy protects
both. Assume the incumbent has paid for VCM admission
\eqref{d:vtag:32d} and AFM's independent frozen-candidate
validation for each record. The two protected
addresses and the current address are distinct
frozen signatures with separated compact
supports. The actuator address is outside
all supports. Three declared residual node
slots suffice while both records are active.

After the next regime is sampled but not announced,
the incumbent stages the opposite catalyst. On its
productive mark it constructs two protected repair
aliquots in context $z_2$, retaining the old parameter
in one and using its own paid test write to place
$-s_e q$ in the other. The same chemistry, work guard,
and challenge window apply to aliquots and operation. For the fixed-mode comparison, the allowance for the difference is $\beta=0$.
Let $D_r=Y^1_r-Y^0_r$ be the difference of the binary whole-system success marks, with arm 1 retuned and arm 0 unchanged. Retain every completed pair, including failed repairs. Pay for both readouts in advance and use a paired completion rule independent of the two marks given the mode and preceding history. Each success requires constructor survival and
the protected second repair. Put $\delta_R=C_R(R_H-R_L)>0$.
Call the initial challenge draw a flip or a stay according to
whether it changes the previous mode. In the reference law with
no further switch, conditional on the productive stage history,
\begin{equation}\label{d:vtag:32m}
\Expect[D_r\mid\mathcal F_{r-1},\text{flip}]=\delta_R;
\qquad
\Expect[D_r\mid\mathcal F_{r-1},\text{stay}]
=-\delta_R.
\end{equation}
Route the same joint outcome to AFM's fixed shadow
challenger as in \eqref{d:vtag:26c}. The proposed VCM release rule
requires its mixture statistic \eqref{d:vtag:26a} to cross
$1/\alpha_2$ with $0<\alpha_2<1$ and then performs AFM's declared finite
diagnostic grace and release transaction. In the reference law a stay gives false-release
probability at most $\alpha_2$ conditional on the stage history. On a flip, for any finite $n$
satisfying \eqref{d:vtag:26b} with $\delta=\delta_R$, the probability of completing all $n$
pairs without statistical crossing is at most $e^{-n\delta_R^2/8}$. For physical release, add the probability of a missed measurement, insufficient precision, or loss during grace and
execution.

For the switched law, let $p$ be the probability of an extra switch by the full
deadline $D$, conditional on the initial branch and the recorded stage history. Each reference
error probability $b_0$ gives the bound $(1-p)b_0+p$. For any fixed finite diagnostic ceiling the
two original error bounds themselves hold at sufficiently small positive $a$ on the finite stage
cells of positive reference probability. The exact mean for a switched repair is derived below.

After release, the AFM rank rule protects only
the first record and leaves the $\theta_2$ direction
available. On a nonempty open set of finite positive
rates, the subsequent paid AFM retune, VCM gate, CR
promotion, and successor renewal execute with positive
probability, strictly improving physical continuation
over the otherwise identical no-retune action from the
post-diagnostic state. A paid post-handoff VCM assay
and AFM frozen validation can admit a new second-channel
record for the successor. Thus the same individual can
finish one unannounced reversal with the first record
continuously protected and a newly justified second
record, without a task label or external record reset.
\end{thm}
\begin{proof}\label{loc:learning-main-8263}
Conditional on either fixed regime, the two aliquots
use independent one-shot repair clocks and
the matched constructor-loss clock, with
whole-system success probabilities
$C_RR_H,C_RR_L$ in opposite order. Their
mean difference is therefore \eqref{d:vtag:32m}. Conditioning on
the earlier catalyst-stage mark does not change it
once the actual regime is fixed. The paired outcomes
are new physical observations after the shadow
challenger is chosen. Equation~\eqref{d:vtag:26c} makes the
VCM statistic equal to the AFM outcome process that compares the record with its challenger, with scale one.
For this first episode the continuing AFM process starts at commitment and receives no routed evidence before the productive stage. In the reference law a stay gives a negative conditional mean, so \eqref{d:vtag:26} applies at any stopping count. A flip gives the detection bound by \eqref{d:vtag:26b}. The fresh episodes below require their own argument.

To compute the switched mean, write $r_H=r_0+q$, $r_L=r_0-q$. Let $f_i(t)$ be the chance of repair before damage by time $t$ starting at rate $r_i$, for $i=H,L$, apart from the independent constructor. A first-step decomposition gives $f_i'=r_i-(r_i+h_R)f_i+a(f_j-f_i)$ with $j\ne i$ and $f_i(0)=0$. Thus $d=f_H-f_L$ satisfies
$d'=(r_H-r_L)(1-f_L)-(r_H+h_R+2a)d$. At finite $t$ there is positive probability of no jump, so $1-f_L(t)>0$. Integration against the positive exponential factor gives $d(t)>0$ for $t>0$. For $a>0$, subtract the fixed-mode equations. The forcing terms $-ad$ and $ad$ give $f_H(t_R)<R_H$ and $f_L(t_R)>R_L$. Thus the second margin for a high start under the switching law is $2C_R f_H(t_R)-1$. If this is used for validation, its derivative along the second coordinate stays nonzero for small $a$ by continuity of the finite matrix exponential. The first channel remains latched at this address.

For a matched pair starting together, let $w$ be the conditional probability just
before exposure that the released arm is in its high mode. The mean is exactly $C_R(2w-1)d(t_R)$ by conditioning on the starting mode. For potential arms timed separately, use $w_1+w_0-1$ in place of $2w-1$, where $w_i$ predicts the released orientation being high at arm $i$'s start from the common preceding history. This
follows by subtracting the marginal success probabilities. In particular, even with a known starting mode, the magnitude is strictly less than $\delta_R$ at positive rate. Equation~\eqref{d:vtag:32m} cannot hold unconditionally through an additional switch.

To bound the decision errors, keep the same finite rule and observe the extra clock in the analysis on $[0,D]$, even after a stop. Its no-ring branch has the reference law. For a stage cell of reference probability $h>0$ conditional on the initial draw, Bayes' formula gives $p\le (1-e^{-aD})/(e^{-aD}h+1-e^{-aD})$. Splitting on that branch gives the stated error bound without treating the clock as independent
of the observed cell. For the stay test stopped by its finite cap, the mixture has positive wealth on a positive-probability noncrossing path, for instance all unfavourable pairs. Its expected stopped wealth is at most one, so the crossing probability is strictly below $\alpha_2$. For a flip use the centred exponential process at tilt $-\delta_R/2$ stopped at count $n$ or the end of the experiment. At count $n$ with $S_n<n\delta_R/2$ its value strictly exceeds $e^{n\delta_R^2/8}$. This gives the strict probability bound even if the count is sometimes missed. At $S_n\ge n\delta_R/2$, \eqref{d:vtag:26b} gives ideal wealth at least $2/\alpha_2$, so a certified lower evaluation retaining at least half the wealth suffices. Since $p\to0$, both inequalities persist over the finite set of eligible counts and positive reference cells for sufficiently small $a$. Reaching any other cell requires an extra switch.

This small-rate range can depend on the cap. Fix $\alpha_2<1/2$, the paid wait $\delta_f>0$, distinct repair rates and the exposure time. For a cap of $n$, take $a=n^{-2}$ in fixed units. Following an initial flip, one switch in the quiet wait and none later restores the stay law for all pairs. The clock factor is $a\delta_f e^{-aD}$. Silence during the wait and a productive low-rate stage have probability bounded away from zero. The stay test crosses with probability at most $\alpha_2$.

Fund $n$ padded slots with $D=O(n)$. Reduce incumbent loss rates and raise finite preparation and readout rates to bound interruption by $1/(4n)$ per slot. A failed aliquot gives a mark. Then $\delta_R$ stays bounded below, and the sample requirement holds for large $n$. Given the initial flip, a productive stage followed by $n$ pairs without crossing has probability at least a constant times $n^{-2}$, since $1-\alpha_2-1/4>0$. This contradicts a uniform exponential miss bound even after averaging over productive stage histories.
Each pair consumes substrate and incurs costs for writing, readout, computation and the target's waiting time.

Before release, the two independent protected rows
span the two-dimensional available space, so AFM's
rank-two projector is $Q=I$ and $\Pi=0$. Consequently the AFM comparator cannot give a nonzero protected base step.
Release changes only the second record's registry
entry. It does not change $\theta$ or the deployed
actuator. With one nonzero row left, the same rank
policy uses all its nonzero eigendirections, giving
$Q=\operatorname{diag}(1,0)$ and
$\Pi=\operatorname{diag}(0,1)$. AFM recomputes its
gradient, sketch, retention, and finite endpoint
checks. The controller pays to erase the obsolete node for the second record. The previous request for its full output then lapses.

The first record's
complete two-coordinate output remains fixed.
There is no fitted or unselected certified
candidate during this update, since successor fitting
begins only after its endpoint has been served.
Thus the active finite request set at the AFM
write consists exactly of the current full vector
and the first protected full vector, at distinct
frozen addresses. The three-slot capacity includes
one now-empty second-record slot. Its erasure is
checked before reuse.
The two-node residual \eqref{d:vtag:32ah} attains the full
comparator output at the current address
and preserves the full output at the first
protected address. Its guard and
capacity checks pass with three predeclared
slots, and its two vector writes and the
obsolete-node erasure are charged.

Later
successor admission creates a new second
protected request only after the AFM update
has finished, so it cannot conflict with
that current endpoint. After the separately funded erasure of the current node, the new second record
freezes the then-current deployed full vector
at $z_2$. Its future residual node starts at
zero, and this later commitment does not change
the checked AFM endpoint or the first protected
output. Let $H_+$ denote one reachable observable
post-diagnostic cell recording that the catalyst mark
was productive, the release statistic crossed,
the crossing count, current work and damage stocks,
and the bounded controller state. Choose the
positive-probability cell in which the incumbent's
damage stocks stayed at their recoverable ready values
while the protected aliquots ran.

Before the
post-diagnostic VCM--AFM decision, execute the
same paid mode-neutral discrete
viability readout, monitor activation,
and subsequent counted refill used in
the matched-aliquot construction.
Require completion while alive with
$w=W$, operative constructor, and
$d_1=d_2=1$ in $H_+$. This is a finite
positive-rate path. The refill and readout
cost and latency are part of the full
diagnostic branch. In this example their law is independent of the mode, so they
do not alter the conditional flip
advantage. Fix the diagnostic cap and the repair rates. A sufficiently long favourable prefix gives a crossing with positive probability on a flip. In the fixed-mode experiment choose one such cell with conditional probabilities $w_+>0$ and $z_+$ after productive staging on a flip and stay respectively. Hold the subsequent diagnostics and mode-neutral preparation fixed as the catalytic rates separate. The stay-to-flip odds are $u_Lz_+/(u_Hw_+)$ and tend to zero.

In the reference law with the equal regime prior,
Bayes' rule gives
$p_*:=\Prob(\text{flip}\mid H_+)>1/2$
on a nonempty open parameter set, and $p_*\to1$
in the separated-rate limit. Register this finite observable cell before measuring its action values in the paid acquisition prefix. Protected copies execute the same diagnostic
protocol and record subsequent no-op, CR-only, and
combined outcomes, as well as all four VCM margins at both perturbations of each parameter, conditional on $H_+$. Because this
cell has positive probability, finite binomial
intervals can be made narrower than the strict
action-value gaps by the argument of Lemma~\ref{d:rV58}.
No hidden regime label is supplied. Choose the paid baseline
margin and derivative enclosures to satisfy the two precision
bounds of Lemma~\ref{d:rV54} in these cells. Replace $p_+$
by $p_*$ in \eqref{d:vtag:32j}--\eqref{d:vtag:32jp}. Those
inequalities and the full four-margin sign conclusion in
\eqref{d:vtag:32aq}, including the nonzero first component,
then hold strictly near the separated-rate limit.

The VCM gate therefore selects
the combined action from the post-diagnostic state
on the calibrated event, with diagnostic
debits and latency already in that physical state.
Choose a preparation window long enough
for the finite assay ceiling and grace period, a finite
reserve above their maximum debit, and a strictly positive but sufficiently small hazard to the incumbent.
The strict post-diagnostic advantage survives these
finite costs by continuity. The controller acts on the observed mark and the threshold crossing. It never observes the hidden regime.

For new-record acquisition in this law, choose AFM's risk threshold
$\tau_{\rm risk}$ strictly between
$1-C_RR_H$ and $1-C_RR_L$. In the successor's actual matched
context, a frozen snapshot of its current setting has
Bernoulli loss $1-Y$ with mean $1-C_RR_H$. A later paid
validation block has a positive-probability finite
prefix whose AFM anytime upper bound \citep{adaptAFM}
falls below $\tau_{\rm risk}$. Separately, the difference between intact and ablated responses of the second channel has strictly positive mean, so sufficiently many paid pairs
can make \eqref{d:vtag:32d} positive on a positive-probability
prefix. Allocate finite record capacity, perform the
AFM commitment and VCM admission only when both
certificates pass, and charge the old-record erasure
and new-record write.

The new record's
AFM readout is frozen using
the \emph{observed successor catalyst}
orientation at commitment, after
the paid matched-context validation.
No hidden regime label is used to
redefine the old record. The new record's sensitivity is again along $\theta_2$. The first record's parameter and evidence remain unchanged. AFM's admission rule initialises the new trace at zero, while any old
second-record trace is removed with its paid record.
All required events have positive rates and a finite
number of paid steps, giving the asserted positive
same-lineage path. Indeed, put $A=C_RR_H$ and $B=C_RR_L$. Conditional on a fixed matched reversal, $m$ favourable diagnostic pairs and $l$ favourable observations in each of the two separate successor tests have potential probability $[A(1-B)]^m A^{2l}>0$ with independent arms. The ablated arm always fails. Earlier crossing can shorten the required prefix. The remaining paid operations each have positive conditional support.

With the full paid schedule fixed, the conditioning mass of $H_+$ is positive. The marked probabilities and their derivatives are continuous at $a=0$ by \eqref{d:vtag:32ab}--\eqref{d:vtag:32ad}. After recalibration under the switched law as in Theorem~\ref{d:rV62}, all strict action, validation and gradient checks persist for small $a>0$. The paths without a switch contribute at least $e^{-aD}$ times the reference path probability. An initial stay with one switch in the quiet wait and none later also gives a reversal, with clock factor $a\delta_f e^{-aD}$ as in \eqref{d:vtag:32ae}. Neither path supplies a mode label.
\end{proof}

\par\Needspace{5\baselineskip}\noindent\textit{Comparing policies before diagnosis.}\enspace To measure the value of selective release, we start both policies at the same ready state. This charges the policy that diagnoses the change for failed tests as well as successful ones.

\begin{prop}[A survival advantage after paying for diagnosis]\label{loc:learning-main-8428}\label{d:rV64}
Fix positive VCM and AFM error allocations and a finite \emph{diagnostic} ceiling satisfying \eqref{d:vtag:26b} for $\delta=.080$. Allow separately funded finite counts for initial calibration, successor admission and validation. Retain the fair challenge prior with no other informative precommitment cue. Each policy in the comparison class makes one irreversible choice of \emph{the identity of the bearer that will provide service} before any informative observation. Both policies start at the same calibrated ready state with the same reserve, candidate supply and deadline.

The turnover policy pays for staging, protected diagnosis, AFM release and write, CR promotion and renewal, and successor record acquisition before counting success. For sufficiently large separate counts, a suitable finite capacity and a common finite deadline, its full same-individual continuation probability strictly exceeds the supremum for the comparison class on a nonempty open set of finite positive rate parameters.
\end{prop}
\begin{proof}\label{loc:learning-main-8433}
For a concrete choice of parameters, keep the two compulsory
repairs at the finite rates of \eqref{d:vtag:38}, with $q=1$,
$r_0=4$, $h_R=1$, $t_R=2$ and $0<d_C$ sufficiently
small. In particular $r_0+q<6h_R+3d_C$. Keep the mismatched repair probability strictly positive. Write $C_R=e^{-2d_C}>.999$. The physical races \eqref{d:vtag:38} give
\[
 C_R R_5>.82,\quad 1-C_RR_5<.18,\quad 1-C_RR_3>.20,
 \qquad \delta_R=C_R(R_5-R_3)>.080 .
\]
Use the catalytic separation of Section~\ref{d:V:sec:joint-interfaces} and set the successor validation threshold to $.20$. This is a single episode of selective release. The controller registers the first certified mixture crossing up to the diagnostic cap.

For the successor, ablation prevents the required repair. The intact-minus-ablated score therefore has mean $C_RR_5$ in the matched cell and the frozen validation loss has mean $1-C_RR_5$. These are means of the scored observations conditional on their physical past and the matched branch, including failed repairs. For a single stream let $A_v(n)=\sqrt{2\log(2n(n+1)/v)/n}$ and $B_v(n)=\sqrt{\log(\pi^2 n^2/(6v))/(2n)}$. With $a,b$ the respective positive shares of the admission and validation levels, choose a common finite $n$ so large that
\[
 A_a(n)+A_{.005}(n)<.82,\qquad
 B_b(n)+A_{.005}(n)<.02 .
\]
All three widths vanish. Apply Theorem~\ref{d:rV44} separately to the two centred streams at level $.005$, using the wider signed range also for the loss in this power calculation. At their respective attained counts $n$, the score then exceeds $A_a(n)$ and the loss plus $B_b(n)$ is below $.20$, except on paths of total probability at most $.01$. The bounds concern the two empirical averages. Power is calculated under the trial law before selection. It allows interrupted inspections and charges failure to attain a count separately. If other estimates must be acquired during this episode, split $.01$ further and increase the counts. The initial calibrated record is shared by the two policies. A comparison from an earlier state must include its acquisition probability and cost.

To check the decision after a crossing, fix a finite cap, pad the remaining comparisons and record when the cap is reached. Each statistically possible crossing
count has a finite positive likelihood under a flip.
There are finitely many of them. Conditional on the physical mode, the stage and comparison races are
independent. If $w_i,z_i$ are the respective probabilities of the padded crossing cell given productive staging on a flip and on a stay, the posterior odds of a stay are $u_L z_i/(u_H w_i)$. Here $w_i>0$ for every used cell because the physical race outcomes have common support and the remaining preparation is mode-neutral. The finite maximum tends to zero as $u_L/u_H$ decreases at fixed repair rates. Thus we can arrange $p_*>.995$ in every such cell. Certify them separately as at $H_+$,
or use the fixed-time sealed report of
Lemma~\ref{d:V:lem:block}. The first implementation charges for the extra cells during initial acquisition.
The four margins and the endpoint in
Theorem~\ref{d:V:thm:step} therefore apply to the
joint move in each such cell. If the mode stays fixed, no change is needed.

To account for all costs on one schedule, fix the diagnostic and successor counts and use the work reserve and padded operations of Lemma~\ref{d:V:lem:funded}. The calibration counts belong to the shared initial preparation. Use the same operating prices and timed windows in calibration. For the finite crossing cells, the strict comparisons permit fixed response tolerances and enough separately funded calibration trials as in Lemma~\ref{d:rV58}. Let $T$ bound its time outside the refill slots and let $L$ bound both the number of required rapid operations and the number of one-packet refills. Include preparation, all measurements, grace, residual writes, verification, erasure and renewal, with enough initial work to meet the guards between fills. A rapid operation in a unit interval with desired rate at least $k$ and competing rate at most one succeeds with probability at least $F(k)=k(1-e^{-(k+1)})/(k+1)$ by integrating its first-jump density. The high catalytic race can obey this bound, with the success probability in the low-rate catalytic race at most $F(1/k)$. The diagnostic, terminal and validation repairs retain their actual fixed rates. Their failures supply their prescribed marks or terminal outcomes.

Use the same positive fuel intensity $\rho$ throughout. For a deficit of $j$ packets, allow $j$ opportunities of duration $R$, counting every accepted input up to the cap. While a deficit remains, the chance of no arrival in one opportunity is $e^{-\rho R}$. If the store fills early, it accepts no further inputs during the remaining wait. Requiring no interfering arrivals outside these slots costs at most $1-e^{-\rho T}$. With a common upper bound $d$ for the independent loss intensity on the exposed lineage, a union bound for excluded histories, including missed matched staging and a false productive stage on a stay, is
\[
 L(1-F(k))+L e^{-\rho R}+(1-e^{-\rho T})
 +(1-e^{-d(T+LR)})+F(1/k)+.01 .
\]
The term for independent loss can cover the entire schedule, even if part of that loss is also included in the terminal comparison. Choose $\rho$ small, then $R$ large, $k$ large and finally $d>0$ small enough to make each term besides $.01$ below $.001$, with $F(k)>.999$ and $e^{-2d}>.999$. The counts needed to attain the specified power for the successor apply uniformly throughout this last survival interval. The finitely many crossing likelihoods stay positive at zero loss by the same race support, so the catalytic separation can be chosen uniformly for sufficiently small loss. Use $d_C\le d$ and include any additional exposed clock in the bound before fixing it. These choices give a total below $.03$ with slack. They use the adjustable rapid rates of the funded construction and a finite common deadline including the refill windows.

On the potential matched flip sequence let $\delta=.080$. At the diagnostic cap $N$, if $S_N\ge N\delta/2$, the interval of tilts $[\delta/4,\delta/2]$ contributes at least $\pi_\delta e^{3N\delta^2/32}\ge 2/\alpha_2$. Thus finite outward precision can certify crossing on this event, including at a ceiling exactly meeting \eqref{d:vtag:26b}. Noncrossing has probability at most $e^{-N\delta^2/8}\le 2^{-4/3}<.4$. A larger cap can reduce this term below $.01$. The flip has prior mass $1/2$.
With no excluded event or missed flip crossing, the decision serves the matched orientation in either initial mode. Its potential catalytic and terminal repair success has mass at least $F(k)R_{50}R_5$, by the independent service and repair clocks. The independent constructor losses have already been charged to the omitted histories. Subtract the union of the omitted events and missed crossings from that potential success mass. A lower bound on complete success, including the post-handoff fit when required, is therefore
\[
 (.815)(.999)-.03-\tfrac12(.4)=.584185>.58 .
\]
This bound uses potential complete trials and
subtracts the mass of all omitted paths, without
conditioning on diagnostic success. Before any informative observation, a single choice matches with
probability $1/2$, and a mismatched constitutive
service succeeds with probability below $.001$
even if repair is free. Thus the comparison class
has value below $.501$, also for a randomised initial choice independent of the draw. A command whose realised serving identity depends on an automatic fallback after observing the physical socket state belongs to a different comparison class. All inequalities are strict
and involve finite counts and finite-time continuous
probabilities. The guard and timing choices persist
on a neighbourhood at fixed capacities. The same strict separation holds for sufficiently slow extra switching. Couple the full policies to their reference paths until the first extra switch. For a fixed schedule, the change in either service probability is at most $1-e^{-aD}$, uniformly over comparison rules, and the finitely many strict checks remain feasible as above.
\end{proof}

\begin{prop}[Limits of a common assay ceiling]\label{loc:learning-main-8494}\label{learn:ceilings}
A diagnostic ceiling alone gives no uniform power guarantee for the subsequent certification, even if it satisfies \eqref{d:vtag:26b}.
\end{prop}
\begin{proof}\label{loc:learning-main-8497}
Fix such a ceiling $N$ and choose the separate validation level $0<b\le e^{-2N}$. At each $1\le i\le N$,
$\log(\pi^2 i^2/(6b))>2i$, so $B_b(i)>1$. Even zero losses give a clipped upper endpoint of one. If every successful replacement requires this certificate and retention implements the old action, keeping that action can match every success of the restricted rule. Here the clipped validation comparison uses a risk threshold strictly below one, as in Proposition~\ref{d:rV64}.

More generally, for squared widths proportional to $\log(Kx(x+c))/x$ on $1\le x\le N$ with $K>0,c\ge0$, the minimum is attained at an endpoint. If $m$ is the smaller endpoint ratio, the concave function $\log(Kx(x+c))-mx$ is nonnegative at both ends and therefore throughout the interval. This also settles integer counts. For exact arithmetic, zero transfer and activation error and all prefix counts allowed, zero validation losses and unit admission scores give the respective best-data criteria
\[
 \min\{B_b(1),B_b(N)\}\le\tau_{\rm risk},\qquad
 \min\{A_a(1),A_a(N)\}<1 .
\]
If even the best observations fail at these endpoints, the test cannot succeed at any intermediate count. High probability of acceptance needs the separate concentration argument in Proposition~\ref{d:rV64}.
\end{proof}

\begin{lem}[Repeated VCM tests of a persistent AFM record]\label{loc:learning-main-8504}\label{d:rV65}
In the stationary two-regime turnover family,
let a record's protected snapshot, frozen
evidence, sketch, and AFM traces persist
across challenge cycles. Charge closure and erasure of the
diagnostic score and count to the cycle that used them.
At each predictable cycle boundary, charge the entering cycle
for initialising a fresh AFM increment and mixture process
\citep{adaptAFM} at $E_{n,0}=1$, before any new release comparison.
Do not erase or reinitialise the protected
record itself. If the work or memory guard
cannot fund the diagnostic reset, no release
test starts in that cycle. Route at most
$N_{\max}$ new paired outcomes to the
fresh instance. Fix the challenger rule for that branch before the episode, and freeze its prediction before each outcome.

Permit at most one
release and one successor admission per
cycle, after the proposed VCM episode's
crossing, the declared AFM grace,
capacity, and endpoint checks, and the
VCM physical gate. Even if the record remains active, a ready
return requires the exiting cycle to have completed its paid
closure and erasure. The next cycle has no outstanding charge
for that episode.
This reset belongs to the proposed VCM release rule. AFM ordinarily accumulates evidence across outcomes routed to the same persistent record. Each episode uses AFM's bounded increment and mixture formula, but restarting the statistic requires a separate release bound.

Let $H_{j,n}$ be the branch-level physical
null that, under the mode and registered
challenger law selected before the episode,
the record's challenger increment has
conditional mean at most zero for every
reachable pre-outcome history in that
cycle. The hidden regime is drawn before that episode and is fixed until its end in this turnover family. The routing and completion conditions are included in each conditional mean.
Conditional on the full history at the
cycle boundary and on any null branch
$H_{j,n}$, the probability of falsely
releasing that record during the episode
is at most its predeclared level
$\alpha_0$. This guarantee holds even
when the same protected record survived
many earlier cycles with opposite-sign
evidence. No old diagnostic wealth is
carried into the new null branch.
\end{lem}
\begin{proof}\label{loc:learning-main-8561}
Once the previous episode, if any, has closed, paid initialisation sets
the new sufficient statistics to $(0,0)$ and $E_{n,0}=1$
before any outcome in the cycle. Conditional
on the boundary history and on a fixed
hidden branch satisfying $H_{j,n}$,
the challenger is fixed before the outcome, which may still be random. Subtracting the fixed margin from a difference
of two losses in $[0,1]$ leaves conditional range length two.
Since the conditional mean is nonpositive, the exponential
bound in \eqref{d:vtag:25} applies on every reached history.
Mixing as in \eqref{d:vtag:26a} gives a nonnegative
supermartingale stopped at the finite diagnostic count. Ville's
inequality bounds its crossing probability
by $\alpha_0$. Requiring additional AFM
and VCM checks can only remove releases.
The branch may be hidden from the controller.
Conditioning on it in the proof supplies
no label to the policy. Earlier evidence still affects the protected record and the choice of challenger. The new e-process starts with no accumulated evidence.

The physical record and its trace state
are unchanged by diagnostic closure, while
the erasure and reinitialisation of the diagnostic score and count are
real transitions in \eqref{d:vtag:2}.
For the test, the controller stores only a bounded count and score for the episode. For a finite-precision
mixture evaluation it compares a certified
lower bound on $E_{n}$ with $1/\alpha_0$.
The controller abstains if the numerical comparison is inconclusive.
This cannot create a false release, and sufficiently precise paid computation detects a strict crossing on the specified finite path of positive probability.
\end{proof}

\par\Needspace{5\baselineskip}\noindent\textit{Errors over the lifetime of the system.}\enspace A later decision is reached only if the individual survives the earlier ones. The probability of reaching each test determines how its error contributes to the lifetime bound.

\begin{thm}[Replacing protected records under a lifetime error bound]\label{loc:learning-main-8601}\label{d:rV66}
Use the example of selective record turnover with a stationary two-regime
reaction law, fixed within each cycle for \eqref{d:vtag:32m},
and the same finite registry slots on every cycle. At each ready state, retain the stable first record and one paid,
validated second-channel record matched to the active
catalyst. After a successful reversal, erase the obsolete
record and admit the successor's record as above.
If the second record persists through a challenge, it retains its AFM protection and trace state. VCM starts a fresh paid diagnostic episode under Lemma~\ref{d:rV65}. After a release, AFM checks the proposed update against every record still active.
Only the second-channel cell is eligible for release during
these cycles. The first channel's stable context has
neither a stage mark nor a threat trigger.
Choose a diagnostic ceiling allowing detection at the registered effect, and separately fund sufficiently large successor admission and validation counts as in Proposition~\ref{d:rV64}. Fix the release branch by the initial mode and the predeclared challenger rule before the mandatory exposure, whether or not a comparison is eventually attempted.
Let each challenge cycle include a mandatory physical interval of duration at least $t_*>0$ and let constructor loss have
an independent hazard of at least $d_*>0$ throughout that duration. The controller cannot disable this hazard. Set
\begin{equation}\label{d:vtag:32n}
s_*:=e^{-d_*t_*}<1.
\end{equation}
Use the same per-cycle diagnostic false-release
level $\alpha_0>0$ for the active second record
and false-admission level $\eta_0>0$ for the proposed successor record, with at most one proposal per cycle.
Split $\eta_0$
between the VCM causal-admission test and AFM's
separate frozen-candidate validation before data
arrive. Conditional on the corresponding physical null at
each fresh episode, the release and admission errors are
bounded by their respective levels given the history at
the start of the test. Under any law satisfying the respective
nulls throughout, the probability of any false decision
over the possibly unbounded material lifetime is at most
\begin{equation}\label{d:vtag:32o}
\frac{\alpha_0+\eta_0}{1-s_*}.
\end{equation} The same bound holds when null and alternative episodes alternate, counting an error only on the corresponding null branch. It also holds conditional on preassigned challenge draws independent of the test and loss clocks, with the nulls evaluated on that sequence. Under this turnover protocol we may even condition on the event that the null holds at every episode reached, provided that event has positive probability.
Thus a declared lifetime budget $\varepsilon$ is met
with the fixed finite-memory choices
$\alpha_0+\eta_0\le\varepsilon(1-s_*)$.
No growing record index or assumed renewal probability
is needed. The repeated diagnostic initialisation,
score erasure, protected-record retention, and
new-record validation are paid and occupy the
declared finite slots. For a finite-precision controller,
compute a rational certified upper bound
$s_*\le\bar s<1$ and choose rational levels
$\alpha_0+\eta_0\le\varepsilon(1-\bar s)$.
The same conclusion follows.
For example, take $\alpha_0=\eta_0=\varepsilon(1-s_*)/2$ and fix a
detectable effect $\delta_R>0$. Equations \eqref{d:vtag:26b}
and \eqref{d:vtag:32n} give the sufficient per-episode release
count
\begin{equation}\label{d:vtag:32q}
N_{\rm rel}\ge
\frac{32}{3\delta_R^2}
\left[
\log\frac{4}{\varepsilon(1-e^{-d_*t_*})}
+\log\frac1{\pi_{\delta_R}}
\right].
\end{equation}
For a smaller rational allocation use $2/\alpha_0$ in place of $4/[\varepsilon(1-e^{-d_*t_*})]$. With the exact split, for fixed $\delta_R$ and mixing law the sufficient count grows
logarithmically as $d_*t_*\downarrow0$.
At $d_*t_*=0$, this physical-lifetime allocation
gives no positive fixed per-record allowance.
The summable allocation in AFM and a
zero-error observation are possible alternatives,
but neither is derived from \eqref{d:vtag:32o}.

Let $\mathcal R_e^\star$ contain the complete funded ready state with the two records, the current catalyst and $\theta_2=s_e q$. The work store is full at $w=W$ after paid replenishment. The calibrated intervals in the stationary action tables are narrow enough for the strict gate after diagnosis and for the AFM checks. The newly admitted second record has zero signed traces and the release episode is closed. The controller has paid to clear all temporary slots and dispose of the nonessential test unit, leaving $\mathsf T=\varnothing$.
The stable first record retains its trace, updated by the
importance signal in \eqref{d:vtag:32ak}. That record alone
contributes a rank-one projector onto the first coordinate.
While the two independent records are protected, their joint
protected space has rank two. Releasing the obsolete second record allows the controller to retune the second coordinate. Admission
of its successor restores rank two.
Let $K_D$ be the full first-return kernel restricted to
paths on which the next hidden regime flips, the
productive stage mark occurs, the paired evidence
releases only the obsolete record, the VCM-gated AFM
retune and same-lineage CR handoff succeed, and the
successor passes paid record admission before the
finite cycle deadline $D$. Then for every $n\ge1$,
\begin{equation}\label{d:vtag:32p}
\begin{gathered}
\Prob_\mu\{\text{first $n$ ready returns are
complete turnover successes}\}
=\mu K_D^n\mathbf1,\\
K_D(x_e,\mathcal R_{1-e}^\star)>0.
\end{gathered}
\end{equation}
For a prescribed successful path, let $L$ be its
number of required positive-rate jumps, excluding
separately scored assay marks, and $M$ its number
of required binary marks other than the initial
productive stage mark. Let $r_*>0$ bound each required jump rate from below, $R^*<\infty$ bound the
total exit rate above, including the required jump, and let
$\zeta_*>0$ be the smallest conditional probability
of those required marks, calculated from the
one-shot race laws $F$ at each stated physical
assay state. As in \eqref{d:vtag:32l}, include the durations
of the scored assays in $T_w$ and charge only the intervening
hazards outside their mark laws to the waiting factor.
In particular, $u_H$ is conditional on the flip and on no holding
loss or input during the initial assay. Let $R^*$ bound the
hazards excluded during fixed waits as well. If each remaining
jump has a slot of width $\delta>0$ and $D\ge L\delta+T_w$, then
\begin{equation}\label{d:vtag:32r}
K_D(x_e,\mathcal R_{1-e}^\star)
\ge \tfrac12 u_H\zeta_*^M
(r_*\delta e^{-R^*\delta})^L
e^{-R^*T_w}>0.
\end{equation}
The prescribed reaction and observation paths give this positive entry without an assumed renewal factor. The probability in \eqref{d:vtag:32p} may decay to zero as
$n\to\infty$. The capacity to renew therefore need not imply perpetual survival. The unconditional lifetime bound \eqref{d:vtag:32o} is independent of AFM's theorem for unbounded streams, which requires summable error allocations for simultaneous coverage. Conditioning on survival through arbitrarily many cycles need not preserve the lifetime error bound.
\end{thm}
\Needspace{5\baselineskip}

\begin{proof}\label{loc:learning-main-8742}
Let $A_n$ be the event that the individual reaches the
start of challenge cycle $n$. Every earlier cycle
exposes the same lineage to at least $t_*$ of the
independent constructor-loss clock. Conditional on
its complete history, survival through that clock is
at most $s_*$. Induction gives
$\Prob(A_n)\le s_*^{n-1}$, irrespective of how
often the controller succeeded or how it selected
later actions. For a null record in cycle $n$, the
fresh VCM diagnostic episode has conditional
false-release probability at most $\alpha_0$
at every stopping count by the preceding
lemma and \eqref{d:vtag:26a}--\eqref{d:vtag:26c}, even if that record
persisted through previous alternative and
null cycles.

The anytime
admission test \eqref{d:vtag:32d} has conditional false-admission
probability at most its assigned share of $\eta_0$
under its null. AFM's anytime validation bound has
the other assigned share under its own risk null.
For a test of level $v$, let $B$ denote the event that it starts in cycle $n$, $H$ its physical null and $E$ its error. Conditioning on the branch and starting history gives $\Pr(B\cap H\cap E)\le v\Pr(B\cap H)\le v\Pr(A_n)$. Sum the three
allocations over all cycles for \eqref{d:vtag:32o}. This also works given initial history and fixed independent challenge draws, which leave the loss clock and fresh tests unchanged.

Let $G$ be the event that the null holds in every episode reached. Let $B_n$ mean we reach cycle $n$ after only null episodes and no error, with a null release branch given the initial mode and frozen challenger, fixed before the mandatory exposure in that cycle. Set $Y=\sum_n\Pr(B_n)\le1/(1-s_*)$. On $G$ the first error must be
a release, since admission requires a release in that cycle. Hence $\Pr(G,\text{error})\le\alpha_0Y$. On $B_n$, loss during the mandatory exposure prevents another cycle with probability at least $1-s_*$. Subtract at most $\alpha_0$ for release.
Termination without release precludes admission and gives $G$ without error. These disjoint events yield $\Pr(G,\text{no error})\ge(1-s_*-\alpha_0)Y$. Taking the ratio gives $\Pr(\text{error}\mid G)\le\alpha_0/(1-s_*)$ if
$Y>0$ and $\alpha_0<1-s_*$. Otherwise the assertion is immediate. The order of transactions matters here. Conditioning a supermartingale on future nulls alone would be invalid.

The controller pays to initialise a fresh release statistic in each eligible challenge cycle even if
the protected record persists. The admission and
validation processes start only for a newly proposed
successor and use fresh post-fitting outcomes.
Every closed release episode erases its sufficient
statistics at the stated cost before another
ready return.

Augment the hybrid Markov state by the finite controller
phase, assay counts up to their predeclared ceilings,
the two record slots, and current work and evidence
state. The policy and error levels are fixed, and the
stationary rate family keeps the paid calibration
tables valid. Therefore the strong Markov property
at full ready returns gives the composition identity
in \eqref{d:vtag:32p}. To exhibit a positive entry, prescribe a paid diagnostic initialisation, a flip and a productive mark. Require enough pairs with $Y^1=1,Y^0=0$ for the mixture statistic to cross its threshold from a fresh zero score. After the AFM grace period, pay to erase the obsolete record, take the accepted base step and complete both writes and checks of the full outputs in \eqref{d:vtag:32ah}. Next, promote the catalyst, carry out the required repair and renew the successor's apparatus. Collect positive pairs for VCM admission, freeze the fitted candidate and require successes throughout its separate finite AFM validation. After the last observation, pay to dispose of the test unit, write the record, refill the fuel store and restore the damage stocks through nonlethal events.

The same path includes the paid AFM trace update and erasure of the residual at the current address after it has served its purpose. Before returning to readiness, the controller pays to clear any remaining temporary memory and closes and erases the release episode. Choose the fixed cycle deadline $D$ and the finite work capacity to accommodate these operations. Each required physical jump has
positive rate and every specified assay mark has
positive conditional probability in either flip
orientation. The independent flip draw contributes $1/2$.
Conditional on that draw, the initial productive assay with
no holding loss or input contributes $u_H e^{-(h_T+\rho)\tau}$.
Its exponential factor is covered once by the fixed-wait
bound $e^{-R^*T_w}$. Each other required mark contributes
at least $\zeta_*$ conditional on its prefix and the prescribed
quiet clocks, and each remaining jump interval contributes at least
$r_*\delta e^{-R^*\delta}$. This gives \eqref{d:vtag:32r},
hence the positive entry in \eqref{d:vtag:32p}.
Paid erasure and
readmission return the two record slots to the same
ready specification, and the first record remains
protected throughout. No external state reset is used.
\end{proof}

\par\Needspace{8\baselineskip}\noindent\textit{Turnover when the regime can switch during the test.}\enspace A change during the diagnostic interval may invalidate its conclusion. We count that possibility in the error allowance and use the histories without an extra switch to bound the probability of a successful return.

\begin{thm}[Record replacement with rare unannounced changes during a cycle]\label{loc:learning-main-8828}\label{d:rV67}
Extend the stationary turnover process of \eqref{d:vtag:32o}--\eqref{d:vtag:32r} by the independent clock in \eqref{d:vtag:32aa}. It changes the mode at rate $a>0$ without warning or a physical reset. The extension adds no wait before the assay. If such a wait is used, include its cost and duration in the path bound for zero switching below. The deadline $D$ covers the complete cycle, including diagnosis, the grace period, the AFM write, successor admission and closure of the episode. A release or admission is false under the corresponding null hypothesis for physical effect or validation in \eqref{d:vtag:32o}, evaluated in the physical mode at the time of the decision.
For a fixed mode, \eqref{d:vtag:32m} and the matched validation construction give the required null bounds for each eligible history before its outcome is observed. Use the proposed rule for a fresh VCM episode with fixed error allowances $\alpha_0,\eta_0$. Suppose that the finite set of actions and AFM checks after diagnosis has the strict margins in \eqref{d:vtag:32j}--\eqref{d:vtag:32jp} and \eqref{d:vtag:32ad} at zero switching. Calibrate the actual marked outcomes at positive $a$ with the same paid coupon protocol. For every sufficiently small $a>0$ that preserves these strict margins, the unconditional probability of any false release or admission over the lifetime of the individual satisfies
\begin{equation}\label{d:vtag:32al}
\Prob(\text{any false decision before absorption})
\le
\frac{\alpha_0+\eta_0+1-e^{-aD}}{1-s_*}.
\end{equation}
Thus the declared budget
$\varepsilon$ is met whenever
$\alpha_0+\eta_0+1-e^{-aD}
\le\varepsilon(1-s_*)$.
For example, choose the fixed
per-cycle levels with
$\alpha_0+\eta_0<
\varepsilon(1-s_*)/2$, fix the paid schedules and a finite $D$ covering them, and then choose a positive $a$ small enough
that $1-e^{-aD}<
\varepsilon(1-s_*)/2$ as well as
\eqref{d:vtag:32ad}. Both choices remain finite
and preserve the declared lifetime
success criterion.
If $c_{\rm turn}>0$ is the minimum
zero-switch paid path bound \eqref{d:vtag:32r}
over all funded ready states in both orientations, with the same full transaction list and the admitted operating tables held fixed,
then the switched-law turnover kernel
has
\begin{equation}\label{d:vtag:32am}
K_D^{(a)}
(x_e,\mathcal R^\star_{1-e})
\ge e^{-aD}c_{\rm turn}>0
\quad(x_e\in\mathcal R^\star_e).
\end{equation}
The bound charges a switch during a
diagnostic as a possible error, even
when the controller's decision happens
to be correct. It makes no claim of
correct turnover after every switch.
\end{thm}
\begin{proof}\label{loc:learning-main-8868}
For any cycle reached alive, split its
paths according to whether the extra
flip clock rings during the full fixed
interval $[0,D]$ after cycle start.
On the no-extra-flip
branch, the starting hidden mode is
fixed throughout every paired outcome
and validation sequence. Conditional
on that mode, the no-flip event in this
fixed interval is independent of the potential
fixed-mode observations. Thus the fresh
episode supermartingale and fresh
candidate bounds give error probability
at most $\alpha_0+\eta_0$ under their
respective current-mode nulls. On the
other branch, count every decision as a
possible error. The branch probability
is at most $1-e^{-aD}$. Hence the
conditional per-cycle error probability
is at most their sum. Exposure to the independent constructor-loss hazard between successive cycle starts still gives
$\Prob(A_n)\le s_*^{n-1}$, so summing
these conditional bounds proves \eqref{d:vtag:32al}.

For \eqref{d:vtag:32am}, include the bounded diagnostic
count and score, record slots, traces,
full-output residual, calibration table,
and controller phase in the state.
The finite switched-law marked kernels
and first derivatives vary continuously
with $a$ by \eqref{d:vtag:32ab}--\eqref{d:vtag:32ad}, and the
registered strict checks therefore
retain their signs throughout some interval of positive $a$ after paid recalibration.
Prescribe the same complete turnover
path used in \eqref{d:vtag:32r} and require no
extra flip before ready return. Its
physical path law, controller decisions,
and paid operations are then those of the example without switches, while the
independent flip clock contributes at
least $e^{-aD}$. This gives \eqref{d:vtag:32am}.
\end{proof}

The family and its finite menu of actions are fixed before acquisition. If the stochastic law itself changes, recalibration uses \eqref{d:vtag:17a}--\eqref{d:vtag:17g} under the stated detection conditions. Section~\ref{d:V:sec:recovery} treats unannounced reversals in each of two physical systems.

\bookpart{construction}{Physical models of renewal}
  {How can a system acquire a reliable procedure for changing its own operation when no such procedure is installed at the start?}
  {The compartment and the exchanging pair realise two different transfers. Sections~\ref{d:block:10} and~\ref{d:block:11} give their construction and recovery estimates. The mechanical example in Section~\ref{d:block:12} isolates the effect of interrupting a load-bearing path. Section~\ref{d:block:13} derives the service law from the local contacts.}

\section{Recovery in a compartment and an exchanging pair}\label{d:block:10}
In the first example, work keeps a single boundary intact. In the second, each member of a pair has its own deadline. They can transfer work to each other, losing some in transit. The total stored work can conceal a shortage that prevents one member from meeting its deadline. The viability of the pair therefore depends on how work is distributed between its members. In both examples the clock starts with the old setting still in place, before diagnosis.

\subsection{Sharing work across two individuals}

Can two individuals keep each other in service when neither receives enough work at the right times to survive alone? We first compare survival with and without a transfer channel under the same supply pattern. We then apply the VCM rule to the pair.

\begin{prop}[Complementary work streams]\label{loc:physics-machines-8}\label{d:rV71}
Consider two bounded, nonfissioning individuals with
separate constitutive repair mechanisms. Each must
spend one work packet per period to remain viable.
The environment alternates between two regimes.
Each store can admit the full three packets before either payment.
In each period exactly one individual receives
three work packets while the other receives none.
The two individuals take turns receiving the input. Both start with
zero reserve. At each period boundary,
the specified work-decay
reaction dissipates all
unused packets irreversibly. A physical
transfer of one usable
packet costs its donor one additional packet,
so the donor loses two and the recipient gains
one. Without transfer, each individual fails
on its first zero-input period, so neither
survives two periods. Now let the member receiving the input transfer one usable packet to the other under an endogenous rule. Both survive every period for as long as the supply pattern and transfer channel persist. Every period
ends with both stores again at zero.
\end{prop}
\begin{proof}\label{loc:physics-machines-33}
In a high-input period the donor's balance is
$0+3-2-1=0$ after transfer and maintenance.
The recipient's is $0+0+1-1=0$. Induction
proves joint viability for every period.
Without transfer, the member receiving no input
cannot pay for maintenance
and fails in that period. Surplus from
an earlier high-input period has dissipated
at the boundary. Each individual faces a period without input within the first two periods. The donor's two-packet debit
includes the one packet lost in
transfer. Coupling creates no work.
\end{proof}

The coupled viable region is a subset of the
product state space. Its coordinates are $(w_1,d_1,w_2,d_2)$. The joint transition law accounts for the cost of transfer. If we remove only the transfer channel, each individual needs at least one additional packet in every period without input to survive on its own. The calculation establishes the physical possibility of co-regulation in this pair. Whether transfer helps under other supply patterns or correlated threats depends on their joint law and the available reserves.

\subsubsection{Applying the same VCM rule to the pair}

In the compartment a new catalyst takes over an indispensable task. In the pair the controller decides whether one member should transfer work to the other before maintenance. We take both members together as the system for this experiment. The rates and actions change, but the controller still uses the four-margin loss in \eqref{d:vtag:32e}, the admission test in \eqref{d:vtag:32d} and both the survival and vital-margin requirements in \eqref{d:vtag:32f}.

\begin{thm}[An update direction for all four margins in the exchange pair]\label{loc:physics-machines-68}\label{d:rV72}
Let $r>B>0$ be integer work-packet amounts,
let the group work cap in \eqref{d:vtag:32c} be
$W\ge 4r+B$, with each local cap at
least $3r+B$,
and choose an integer common-prefix debit
$C\in[0,B]$.
After a passive input at the start of one
challenge, the high and low members have
respective local work stores
\begin{equation}\label{d:vtag:37}
(w_H,w_L)=
\begin{cases}
(3r+B,0),&e=0,\\
(2r+B,r),&e=1.
\end{cases}
\end{equation}
The hidden mode $e$ is not reported. The
paid total-work readout is $3r+B$ in either
mode. For a given bundle, the high store pays the prefix debit $C$. This covers sensing, computation, random choice, constitutive protection and any accepted AFM write. The prefix takes time $\ell\ge0$. We hold the recorded number of operations, the debit $C$ and the latency $\ell$ fixed when differentiating with respect to a parameter.
Baseline and updated bundles may have
different funded prefix debits and
latencies. The constructor hazard begins immediately
after the prefix debit and
persists throughout the prefix latency
and the subsequent action window.
Both members then need $r$ work packets for
indispensable maintenance.

A transfer action
$T$ removes $2r$ from the high store and
delivers $r$ to the low store. The no-transfer action $N$
leaves both stores unchanged. An attempted action or
maintenance debit that cannot be paid
leads to the registered absorbing failure
at the maintenance deadline $\ell+h$.
A finite-capacity monitor prepaid in $C$
registers the physical endpoint
immediately after maintenance. The work-decay channel exports unused packets on absorption or, if the period succeeds, after the monitor records the endpoint. Each member starts with
one operative constructor token and
zero damage. Before the maintenance
deadline $\ell+h$, where $h>0$ is
the post-prefix action window, an independent
constitutive hazard at total group rate
$\mu(\theta_1)>0$ moves one constructor token to a designated waste compartment and sends the group to the absorbing failure state.

The fixed prefix pays for the
protection bias $\theta_1$ from its
budget $C$. The bias satisfies $\mu'(\theta_1)<0$.
The target routing action must
finish within the action window. Its two competing clocks
have rates $\kappa_{\rm clock}p(\theta_2)$ and
$\kappa_{\rm clock}[1-p(\theta_2)]$, so the common
hazard-survival and completion factor
for this fixed bundle is
$R(\theta_1;\ell)=
\exp[-\mu(\theta_1)(\ell+h)]
(1-\exp[-\kappa_{\rm clock}h])
\in(0,1)$, with
$\partial_{\theta_1}R>0$.
Write $R(\theta_1)$ for this
fixed-$\ell$ factor below.
The material ledger records any loss of a
constructor token, and the work ledger
records all successful maintenance debits.
The one-period construction does not
by itself assemble its protected
test chamber.
An internal competing-rate choice selects
$T$ with probability
$p(\theta_2)\in(0,1)$ and $N$ otherwise,
with $p'(\theta_2)>0$. These clocks and
work costs are the same in both hidden modes.

The local work constraints allow survival only with $T$ in mode zero and
$N$ in mode one. Hence, writing
$q_0=p(\theta_2)$,
$q_1=1-p(\theta_2)$, and
$s_0=1,s_1=-1$,
\begin{equation}\label{d:vtag:37a}
S_e(\theta)=R(\theta_1)q_e(\theta_2),
\qquad
w^{\rm alive}_0=B-C,\quad
w^{\rm alive}_1=r+B-C .
\end{equation}
Use \eqref{d:vtag:32c} on the coupled boundary with
$w=w_H+w_L$, $c$ operative only when both
constructors remain, and two registered
member-damage margins. All four coordinates
equal $-1$ on group failure. On a successful
challenge, let
$v^{\rm alive}_{e,k}$ be their fixed physical
values. In particular
$v^{\rm alive}_{e,w}=
(w^{\rm alive}_e+1)/(W+2)$ and
$v^{\rm alive}_{e,c}=
v^{\rm alive}_{e,d_1}=
v^{\rm alive}_{e,d_2}=1$.
Then for every $k\in\{w,c,d_1,d_2\}$,
\begin{equation}\label{d:vtag:37b}
F_{e,k}(\theta)
=-1+S_e(\theta)
\bigl(1+v^{\rm alive}_{e,k}\bigr).
\end{equation}
At the paid decision, freeze the four nonnegative weights in \eqref{d:vtag:32e}. In this case each is strictly positive. The
constructor and damage coordinates
currently equal one and have
expectation $2S_e-1<1$, while the group initially holds more work than remains after either successful outcome and the
failure outcome is $-1$. Thus $\underline F_{0,k}\le F_{0,k}$ makes
every baseline shortfall $q_k$ positive. For urgency, \eqref{d:vtag:37b}
gives $S_0=(1+F_{0,c})/2$ (here the subscript $0$ denotes the baseline bundle, regardless of mode), so the same constructor
interval supplies a survival lower bound $(1+\underline F_{0,c})/2$.
This and any other valid simultaneous lower bound are at most $S_0<1$.
Hence $u>0$ in \eqref{d:vtag:32e} without an extra measurement.
Set
$A_e=\sum_k\omega_k
(1+v^{\rm alive}_{e,k})>0$.
The \emph{complete} weighted physical
loss has the exact gradient
\begin{equation}\label{d:vtag:37c}
g^{(e)}_1=-R'(\theta_1)q_eA_e<0,
\qquad
g^{(e)}_2=-R(\theta_1)s_e
p'(\theta_2)A_e ,
\end{equation}
so $g^{(0)}_2<0<g^{(1)}_2$.
In a separately funded protected context, preload the low member with $r$ work packets and the high member with $3r+B$. Both $T$ and $N$ then leave enough work for maintenance whenever
$C\le B$. Registering only group
continuation in that context gives
behaviour $\Phi_1=2R(\theta_1)-1$
and a nonzero first-coordinate
sensitivity. Under the same AFM
projector $\Pi=\operatorname{diag}(0,1)$
for this one-record context and a
certified small accepted step
$d=-\alpha\Pi g^{(e)}$, the compatibility
fraction is
$\kappa=(g_2^{(e)})^2/
[(g_1^{(e)})^2+(g_2^{(e)})^2]\in(0,1)$,
and
\begin{equation}\label{d:vtag:37d}
S_e(\theta+d)>S_e(\theta).
\end{equation}
The improvement remains strict in a nonempty neighbourhood of finite positive rates and costs, even after accounting for the prefix, endpoint writes and learning latency, provided the actual baseline and updated completion factors satisfy
$R_{\rm up}q_e(\theta_2+d_2)>
R_{\rm base}q_e(\theta_2)$.
The pathwise gate \eqref{d:vtag:32f} additionally
requires paid confidence intervals
strictly separated around these two
values and
$R_{\rm up}q_e(\theta_2+d_2)
\ge(1+v^{\rm alive}_{{\rm up},k})^{-1}$
for each registered vital coordinate.
\end{thm}
\begin{proof}\label{loc:physics-machines-251}
In mode zero, after a transfer and both
maintenance debits, the high and low
balances are $B-C$ and zero. Without
transfer the low member cannot pay $r$.
In mode one, without transfer the balances
are $r+B-C$ and zero. With transfer the
high member would require $3r+C$ packets
from an input of $2r+B$, which is
impossible because $B<r$. Thus only the stated choice of
route permits survival,
independently of the common debit $C\in[0,B]$.
The transfer changes total group work by
$-r$. The donor loses $2r$, the recipient
gains $r$, and the extra $r$ is dissipated.
Writing $N_T,N_H,N_L\in\{0,1\}$ for
completed transfer and actually paid
member-maintenance debits, and $D$
for cumulative decay or failure export,
every event path obeys
\[
w_H(t)+w_L(t)+D(t)
=I_\Sigma-C_{\rm paid}(t)
-rN_T(t)-rN_H(t)-rN_L(t),
\]
where $I_\Sigma=3r+B$ for the target
and $4r+B$ for the protected context.
An unaffordable attempted debit leaves
its count at zero and triggers failure.
No negative work store is allowed.
The constructor-token count plus its
registered waste count remains two.
Thus neither usable work nor constructor
material is created by coupling or
by the controller.

Conditional on either routing branch,
both constructors survive
the independent hazard until $\ell+h$ with probability
$\exp[-\mu(\theta_1)(\ell+h)]$.
The competing action clocks have
constant total rate $\kappa_{\rm clock}$, so
their probability of completion before
$h$ is $1-\exp[-\kappa_{\rm clock}h]$ independently
of $\theta_2$. The product of these probabilities is
$R(\theta_1)$. A hazard event sends
a constructor token to waste. On
survival the token remains in place.
The damage registers stay at zero.
This proves \eqref{d:vtag:37a}. On each surviving branch the registers
have the terminal values given above.
Failure sends every coordinate to $-1$.
Conditioning on these two outcomes
gives \eqref{d:vtag:37b}. Differentiating with weights
frozen, as \eqref{d:vtag:32e} requires, gives \eqref{d:vtag:37c}.
The true decrease in the
constructor continuation margin is $1-(2S_e-1)=2(1-S_e)>0$.
The lower confidence bound makes
the operational $q_c$ at least this
large.

The same argument applies
to both damage shortfalls. The
maintenance and transfer debits give
a positive work shortfall. Thus all weights
and $A_e$ are positive.
In the protected context, the high store
can pay $C+2r+r\le3r+B$ and the low
store starts with $r$, so either action
survives maintenance whenever the
common constructor hazard is avoided
and an action completes. Its continuation
behaviour depends only on $\theta_1$.
At the protected AFM address one may
register the AFM transform
$\psi_p(y)=2R(y_1;\ell_p)-1$ with
$y=G_\theta(z_p)+S(z_p)$ and
$s_p^{(1)}=0$. For this fixed context, the transform equals the protected survival margin. Its row is parallel to
$(1,0)$.

A compatible update has
$d_1=0$ and keeps that physical
margin unchanged, while \eqref{d:vtag:32ah}
separately restores the complete
two-output finite endpoint.
A change in the environmental law can invalidate the registered margin. Releasing it still incurs a cost.
The extra protected-context input and
every test and disposal debit are charged
outside the target period. The rank-one AFM projector for
the protected context leaves
the second direction available. The step in
\eqref{d:vtag:37d} increases $p$ when $e=0$ and
decreases it when $e=1$, and $R>0$.
The exact pathwise survival
probability therefore increases. The complete
two-output endpoint construction \eqref{d:vtag:32ah}
applies to distinct paid group-context
addresses with a protected row supported only on the first
coordinate. The construction still requires checks on
capacity, retention, the comparator and writes.

For an explicit nonempty parameter
region, take $r=10$, $B=5$, $W=45$,
$h=1$, $\kappa_{\rm clock}=10$,
$\mu(\theta_1)=10^{-3}e^{-\theta_1}$,
and $\theta_1=0$. Let the baseline
have $(C,\ell)=(1,1/10)$ and the
updated bundle $(C,\ell)=(2,1/5)$.
Choose $q_e=0.95$ before and $0.96$
after the projected step, attainable
by an interior monotone $p$ in either
mode. Since
$R_{\rm up}>
(1-0.0012)(1-0.00005)>0.99875$,
the updated survival exceeds $0.9588$.
Baseline survival is below $0.95$.
The tightest updated vital-margin
condition is the mode-zero work
coordinate, where it is
$S_{\rm up}\ge47/51$, with $47/51<0.922$.
All four true expected margins are
therefore positive. All these inequalities are
strict, so the result persists
in a neighbourhood of positive
rates, costs and latencies. Finite paid
assay counts can make confidence
intervals narrower than the strict
survival gap on a covered path
when the paired transfer floor \eqref{d:vtag:7e}
is below the available slack.
The integer work surplus $B$ funds every
listed prefix debit while $r>B$
preserves the routing dichotomy.
\end{proof}

\par\Needspace{5\baselineskip}\noindent\textit{Estimating the direction of change.}\enspace The gradient above is conditional on the physical mode. The controller does not observe that mode directly. It needs a bound on how accurately the available trials reproduce the direction of the update.

\begin{prop}[Transferring gradient estimates in the exchange pair]\label{loc:physics-machines-393}\label{d:rV73}
Fix one decision state, one frozen
four-weight vector from \eqref{d:vtag:32e}, and
one paid diagnostic event identifying
mode $e$, with no mode switch over
the ensuing assay and target challenge.
Suppose
the paid two-sided assays \eqref{d:vtag:21a}--\eqref{d:vtag:21c}
for the four physical margins are
available on a trust ball and give
rowwise errors $\delta_{kj}$,
including their nonvanishing
stage-to-operation allowances.
With
$\widehat g_j=-\sum_k\omega_k
\widehat J_{kj}$ and
$\varepsilon_j=\sum_k\omega_k
\delta_{kj}$, the same coverage event
implies
\begin{equation}\label{d:vtag:37e}
|\widehat g_j-g_j^{(e)}|
\le\varepsilon_j,\qquad
\varepsilon_2<|g_2^{(e)}|
\Longrightarrow
\operatorname{sign}(\widehat g_2)
=\operatorname{sign}(g_2^{(e)}).
\end{equation}
If also $\varepsilon_1<|g_1^{(e)}|$,
the measured full-loss gradient has the correct sign in both
components and the compatibility
fraction after AFM projection is
strictly between zero and one.
The physical step still executes only
if the gate \eqref{d:vtag:32f} and all AFM transaction
checks pass and the actual costs permit the
update when compared with the baseline.
\end{prop}
\begin{proof}\label{loc:physics-machines-430}
The first inequality is the triangle
inequality applied to all four rows
with the weights frozen. Strict
separation from zero preserves each
sign. The protected projector deletes
the first component but retains the
nonzero second component, giving the
stated fraction. The signs of the mean gradient components alone cannot establish that the controller can execute the step.
\end{proof}

\par\Needspace{5\baselineskip}\noindent\textit{The work required for a paired test.}\enspace A comparison between two settings requires two copies of the test conditions. Their initial resources, the transfer between the members of each pair and the cost of clearing the test sites all enter the balance.

\begin{prop}[Matched trials in the exchange pair]\label{loc:physics-machines-446}\label{d:rV74}
Extend the finite exchange process \eqref{d:vtag:37}
by adding two nonessential slots for test pairs
$a\in\{1,2\}$. An empty slot has
material occupancy
$Z_a=(s_H,s_L,c_H,c_L,h_H,h_L)=0$,
recording two shell packets, two
constructor packets, and two prepared
damage-site packets. Six guarded
positive-rate preparation reactions
fill these sites one at a time from
external feedstock. Each reaction
imports exactly one material packet,
has a positive work debit $b_j$ from
the focal high store, and is catalysed
by an operative focal constructor
without consuming it. No shell is
challenge-ready until all six
sites are filled. A failed or partial
shell occupies its slot until a
positive-cost disposal exports
every remaining packet.

The test pair has the same local
constructor hazard, action clocks,
maintenance guards, and anonymous
four-port wiring template as the
focal pair. Its two local work stores
receive registered environmental
inputs under the same current hidden
mode $e$, without revealing $e$
to the controller. An independently
paid protected-context load can
instead set its work inputs to
$(3r+B,r)$. Forced $T$ or $N$
test arms are padded with actual
work and delay so that, from a
matched post-preparation state,
their local augmented generators
equal the corresponding focal
forced-arm generators under the
same fixed law. Test clocks are
independent conditional on the
common environmental mode.
Prepaid monitors collect the
survival and raw-port marks.

The work probe and the two single-site damage interventions of the anonymous four-port lemma operate only on test pairs. Each is a guarded reaction from an ordinary input state
$w_H+w_L=3r+B<W$. The work
probe imports one counted work
packet. Each impact relabels
one prepared damage site from
$d_i=0$ to $d_i=1<D_i=2$.
Put the extra work in the low store. It has room even when the high store is at its local cap.
A matched sham spends the same
readout and actuation work.
The port snapshot precedes the
action window. A failed snapshot leaves
the pair incomplete.
For the exact four-port
transducers specified in the
anonymous-port lemma, each
completed intervention pair has
its deterministic one-sparse
signature. One completed pair
of each of the three types
therefore fixes the unknown
permutation by direct comparison.
For noisy readings use the predictable sampling and transfer conditions of Lemma~\ref{d:rV46}. Its simultaneous bound identifies each changed port once twice the total error radius is below that port's signal amplitude.

Start both test slots empty. Let $w_\Sigma$ sum the focal
and occupied test work stores,
let $I_w$ count all admitted
environmental work imports,
and let $E_w$ count boundary
decay and disposal exports.
Let $B_{\rm prep}$ sum the
actually executed six-channel
preparation debits, and
$B_{\rm ctrl}$ sum every focal
and test sensing, actuation,
memory, AFM, and disposal
debit not counted as preparation
or maintenance. For each
occupied pair $a$, including the
focal pair $F$, count actual
transfer and member-maintenance
debits by $N_{T,a},N_{H,a},N_{L,a}$.
Then every pre- and post-failure
event path satisfies
\begin{equation}\label{d:vtag:37f}
\begin{aligned}
w_\Sigma(t)+E_w(t)
={}&w_\Sigma(0)+I_w(t)
-B_{\rm prep}(t)-B_{\rm ctrl}(t)\\
&-r\!\sum_{a\in\{F,1,2\}}
\bigl(N_{T,a}(t)+N_{H,a}(t)+N_{L,a}(t)\bigr),\\
\mathbf1^{\mathsf T} Z_a(t)+E_{M,a}(t)
={}&\sum_{j=1}^{6}N^{\rm prep}_{a,j}(t),
\quad a=1,2,
\end{aligned}
\end{equation}
where $E_{M,a}$ counts constructor-loss
waste and every packet exported at
disposal. The focal material
balance is unchanged by its
catalytic assistance. Impacts on prepared damage sites
change their labels while
preserving the number of packets. The balances include aborted preparations and tests. Clearing the occupied slot still incurs the disposal cost.

Choose the finite per-period focal
surplus $B$ above the fixed work
cost of the intended two-slot
preparation, readout, disposal,
and one focal controller prefix.
Then choose $r>B$ and
$W\ge4r+B$. With positive finite
preparation, input, and clock
rates and positive time for each required step, there is a positive probability
that the system can fund and
complete any prescribed finite
number of pairs over finitely many
recurrent input periods while
the focal constructors survive.
We count each new passive input in $I_w$ and carry the focal work balance forward without resetting it.
Fix the law and mode. Match the padded starting states after charging for acquisition, test disposal and the return to a focal state with enough work to proceed. If empty slots remain inert during operation, the local augmented states that determine the outcome have isomorphic generators. The forced-arm allowance for transferring a test result to the target in \eqref{d:vtag:7e} is then exactly zero.
If the law may change between
test and target, its reachable
two-arm allowance from \eqref{d:vtag:7e}
replaces zero. Under a fixed
mode during a simultaneous
two-slot $T/N$ diagnostic, there is a positive
probability that a test pair
survives and thus
identifies the viable route
without a mode label.
\end{prop}
\begin{proof}\label{loc:physics-machines-606}
Each preparation increments one
entry of $Z_a$, imports one
packet, and debits $b_j$ from
the focal high store. A constructor loss
or disposal
transfers the corresponding
material to
$E_{M,a}$. No other listed
reaction changes material
occupancy. Work imports,
preparation and controller
debits, transfer dissipation,
maintenance, and exports have
exactly the increments shown
in \eqref{d:vtag:37f}. Induction over the
finite admitted jump sequence
proves both balances, including
partial preparations and
failures.

The choice $B$ above the
finite within-period debit
keeps the focal high-store
guards valid in either mode.
The remaining period uses the
viable route of \eqref{d:vtag:37a}. Its
conditional survival
probability is positive.
Every required finite-rate
preparation, input, monitor,
and disposal event has positive
conditional probability before
its finite local deadline.
Multiplying these finitely
many positive factors gives a
funded path for any fixed
finite count. It does not give
a uniform lower bound as the
count grows. Consider a matched forced arm after
preparation, at a new ready state
whose costs have been counted.
Relabelling the states of the test
pair to match those of the focal
pair conjugates the local augmented
generators and initial laws, including
failure, work, mode, action
phase, and observation mark.

Empty test slots have no
transition affecting that
local challenge. The test
assembly cost remains in
the full acquisition policy,
though it is not replayed
inside this conditional
forced-arm law. Equation~\eqref{d:vtag:7e}
therefore has zero initial,
generator, and deadline-kernel
differences for a fixed common
mode. A later unannounced
change destroys that equality
unless its changed path is
included in the transfer
enclosure. Finally, by the
local work guards, in fixed
mode zero only $T$ can
survive and in fixed mode one
only $N$ can survive. The
viable forced arm has
probability $R>0$.
For this exact interface, the
anonymous-port result follows from a
single completed pair of each type.
The work import changes only
$Z_{\pi(w)}$ by
$1/[2(W+2)]$, the two impacts
change only their respective
damage ports by $-1/4$,
and the remaining port is
$\pi(c)$. All compared
snapshots include the same
paid readout debit.
\end{proof}

\par\Needspace{5\baselineskip}\noindent\textit{Fitting the tests and the update into one budget.}\enspace The same work capacities must allow observation and leave each member able to meet its own deadline. We choose these capacities after bounding the cost of every permitted partial sequence.

\begin{cor}[When the exchange pair can afford an accepted update]\label{loc:physics-machines-693}\label{d:rV75}
The two-slot material construction,
anonymous-port probes, complete
four-margin loss, and physical
improvement inequalities hold simultaneously on
a nonempty region of
finite parameter values. Let $K\ge1$ be an
integer upper bound on the work actually spent in
one finite scheduled
transaction involving two-slot
preparation, readout,
disposal, controller operations
and AFM, including each
partial or failed prefix.
At a predeclared finite
precision, choose
\begin{equation}\label{d:vtag:37g}
B=2K+2,\qquad
r=B+1,\qquad
W=4r+B=5B+4.
\end{equation}
Every group-local controller
debit is at most $K<B$, so
the focal and test work guards
preserve the correct route
in either mode. A fixed
finite instruction catalogue
with positive per-bit charges
admits such a choice because its
required work-boundary word
width is $O(\log W)$, while
$B$ grows linearly.
With $h=1$, $\kappa_{\rm clock}=10$,
$\mu(\theta_1)=10^{-3}e^{-\theta_1}$,
$\theta_1=0$,
$\ell_{\rm up}\le1/5$ for
the current finite controller
transaction after test
construction and a fully costed
return to the ready state,
and a paid decision on
the coverage event at which $q_e$ rises from $0.95$
to $0.96$, the updated survival
is above $0.9588$.
At $C_{\rm up}\le K$,
the tightest nonnegative-margin
threshold is the mode-zero
work condition, and it is
strictly below $10/11$.

The baseline with $q_e=0.95$
has survival below $0.95$.
Thus sufficiently narrow,
valid intervals at
the gate strictly
separate the two actions. The six-packet
preparations and the three exact
port probes can occur on a
positive-probability funded
history before this decision.
Their actual debits and failed
branches remain in \eqref{d:vtag:37f}.
This establishes joint local
feasibility. Whether the update
offers an ex ante advantage
over the entire calibration
history remains open here.
\end{cor}
\begin{proof}\label{loc:physics-machines-761}
For any specified finite
transaction and memory
precision, the number of
instructions and charged
stored bits is finite.
Choose positive fixed
instruction durations for
the current accepted
transaction with total at
most $1/5$. The time spent constructing the tests
earlier is random and enters the
acquisition cost separately from
the local latency $\ell_{\rm up}$.
For example, two complete preparations cost twelve units. If the control operations cost another five units, take $K\ge17$ even before adding any larger memory, monitor, disposal and scheduling costs. The two test inputs themselves arrive through the counted passive inlet. The high member can pay for the entire sequence since its input is at least $2r+B$ and $K<B$. The test-only interventions do not diminish the focal low store. The same bound covers prefixes if we reserve the maximum cost of aborting and clearing the slots at each step.
If the work-store width
changes with $W$, its
additional per-operation
bit cost is bounded by
$K_0+K_1\lceil\log_2(W+1)\rceil$
for fixed finite constants
$K_0,K_1$. Since
$W=10K+14$, a sufficiently
large finite $K$ dominates
this logarithmic bound and
all other fixed instruction
costs. Thus the transaction can
be funded even after
allowing for the cost
of a larger register.
Equation~\eqref{d:vtag:37g} then
satisfies every cap and
routing inequality in \eqref{d:vtag:37}.
As in \eqref{d:vtag:37d}, the updated
survival factor exceeds
$0.99875$, so
$S_{\rm up}>0.9588$.
For mode zero and the
largest possible debit
$C_{\rm up}=K$, the
successful work amount is
$B-K=K+2$, and
\[
v_{0,w}^{\rm alive}
\ge\frac{K+3}{10K+16}
>\frac1{10}.
\]
Hence its nonnegative-mean
threshold is below $10/11$.
The thresholds are weaker for
work in mode one and for the
constructor and damage margins.
The baseline survival is
strictly below $q_e=0.95$ since $R_{\rm base}<1$. For example, take $p(y)=y$ locally and start at $.95$ or $.05$ according to the identified mode. With the certified sign from \eqref{d:vtag:37e}, $\alpha=.01/|\widehat g_2|$ gives the required change along the free axis. An outward error below $.004$ in each survival and margin bound suffices for the gate.
All comparisons have strict
slack and persist under
small positive perturbations.
The preceding proposition
supplies the finite paid
path for the three exact
probes. Whether the improvement offsets the acquisition cost remains a separate question.
\end{proof}

The hidden mode is not supplied as an
input to this controller. For a paid
posterior $\pi=\Prob(e=0\mid\mathcal F_t)$
and one frozen full-loss weight vector,
its second gradient component is
$g_2=-Rp'[\pi A_0-(1-\pi)A_1]$. The survival derivative is $S'_2=Rp'(2\pi-1)$. Write $\pi_* =
A_1/(A_0+A_1)$. Since $R,p',A_0,A_1$ are positive, the product $(-g_2)S'_2$ has the sign of
$(\pi-\pi_*)(\pi-1/2)$. This gives the exact test for a strict first-order survival gain under
projected loss descent. At $\pi=1$, for example, $g_2<0$ and $S'_2>0$. In fact $A_1-A_0=\omega_w r/(W+2)>0$ at the common debit, so $1/2<\pi_*<1$. Near both endpoints, descent
increases survival. Between the thresholds it decreases survival, and at either threshold
the first-order gain is zero. For a finite displacement at fixed completion factor the exact change
is $R(2\pi-1)[p(\theta_2+d_2)-p(\theta_2)]$. When costs change the completion factor, the separate
gate \eqref{d:vtag:32f} compares the two paid probabilities. While the mode
remains fixed, two paid test pairs isolated from the focal pair
use the ordinary input split in \eqref{d:vtag:37}. One tests $T$
and the other $N$. In each mode only one pair can survive and
does so with probability $R>0$. Its survival identifies the mode.
If both pairs fail, their joint likelihood $1-R$ is the same in
both modes, so the prior is unchanged.
The direct-sum work and
material ledger must account
for every test, work
input and chamber disposal. Section~\ref{d:V:sec:recovery} uses \eqref{d:vtag:37f}
for a repeated operating cycle, with both test
failure and successful correction included.

\subsection{Recovery from the first instant of a reversal}
\label{d:V:sec:recovery}

\noindent\textit{Initial conditions for recovery.}
We start the clock before a fresh, independent draw between the two equally likely environmental settings. The old mechanism and its records are still in place. We report recovery probabilities both before the draw and conditional on either outcome. A second, unannounced switching clock
acts inside a challenge. The old mechanism retains its original grace
interval. The calculation includes all observations,
work, loss and renewal during that interval. For a finite time budget the guarantee concerns the probability
of recovery, including missed alarms. At a control decision the
quantity in \eqref{d:vtag:32t} is the mean conditional on the \emph{actual
observable history}. An adverse hidden outcome can still
cause death on a certified branch.

Two difficulties arise. First, an arbitrarily small step can improve an unsafe policy without passing \eqref{d:vtag:32f}. Second, a separately reported timeout may reveal nothing about the mode. If the timeout is equally likely in the two orientations and the prior is uniform, the posterior is still uniform. Whichever route is chosen in the exchange pair, survival averaged over this posterior is at most $1/2$. In the exchange pair of \eqref{d:vtag:37}, this is too low to keep the expected work margin in \eqref{d:vtag:37b} nonnegative. Increasing the number of assays alone cannot rule out this outcome. We specify the observable
experiment, including its response to a timeout, before doing any
statistical calculation.

\subsubsection{One actuator update and two physical interfaces}
\label{d:V:sec:joint-interfaces}

Consider two bounded coordinates $(x,y)$, initially $(0,s)$ with
$s\in\{-1,1\}$ the installed sign read from the actuator. The two detents of the second
control are two units apart. Use
$s_e=1,-1$ for the physical orientations in the proof. Only the
installed sign and raw marks enter the algorithm. We write $C$ for
the catalytic compartment and $X$ for the exchange pair in the
analysis. Both expose a guarded array of intervention codes,
a current port, two distinct probe configurations, an actuator read
port and a socket that may hold a spare. An absent physical
transition fails its syntax guard. The control program enumerates
the same binary codes in the same order, including both detents,
both intact and disconnected probes and the options of using or
omitting each available spare. The program receives no label identifying the physical system. In a protected experiment the second detent is simply the other position of the actuator, chosen independently of the outcome. A write to the focal system still requires the comparator described below.

In $C$ take $h_R=1$, $t_R=2$, $r_1=50+x$,
$r_2=4+s_e y$. Each repair costs $b_i=(W+2)/1000$
on an integer subsequence of capacities. Use slow positive fuel
rates bounded by one during the short forecast \eqref{d:vtag:32af} and a separate rapid
filling phase. Prefix and return hazards are included
below. Write $R_j=F(j,1,2)$, so
\begin{equation}\label{d:vtag:38}
\begin{gathered}
R_{50}>.980,\quad .833<R_5<.834,\quad
 .749<R_3<.751,\\
 .815<R_{50}R_5<.819,\qquad R_{50}R_3<.737 .
\end{gathered}
\end{equation}
These follow from $R_j=j(1-e^{-2(j+1)})/(j+1)$, using
$e^{-8}<.00034$. Choose the constructor survival factor
for the repair window to exceed $.999$.
The protected configuration $P$ has the second repair already
satisfied. With its first actuator disconnected the first stock
cannot meet the deadline. The route configuration $V$ has the
first repair already satisfied. There the ablation applies the
other detent, padded to the same time and work. The two
intact-minus-ablated effects at match are
$C_RR_{50}$ and $C_R(R_5-R_3)>.080$. The second changes sign on
reversal. The latch makes the stable response independent
of the second actuator throughout its range.
The repair contexts test continuation without imposing the
separate production demand of the current context.

In $X$ keep the two guards, influx, transfer loss, decay and
endpoint of Theorem~\ref{d:rV72} with the initial stores in \eqref{d:vtag:37}. Use the work scaling of \eqref{d:vtag:37g} and
\begin{equation}\label{d:vtag:39}
p(y)=\frac{1}{1+19^{-y}},\qquad
 \mu(x)=\mu_0e^{-x},\qquad h=1,\quad \kappa_{\rm clock}=10 .
\end{equation}
In each final window $R>.998$ at $x=0$ for the complete
latency determined below, with $\mu_0(\ell+1)<.0012$.
The short prefix of the local example \eqref{d:vtag:37g} is unnecessary.
The protected configuration $P$ is
the extra-input experiment of \eqref{d:vtag:37d}. Disconnecting the protection
actuator exposes a rate-two loss channel for the same padded
duration. The survival probability then drops by more than $.85$. In $V$ use
the ordinary paired stores and the detent ablation above.
The effect is $.90R$ at match and $-.90R$ at reversal.
Only test copies are forced for the port and forced-arm
experiments. Neither the installed old setting nor an externally
chosen correct route is substituted for the paid update.

For both interfaces, $P,V$ denote the two
configurations identified by the following rule. Use the exact
anonymous probes of Lemma~\ref{d:rV46} with the coverage bound \eqref{d:vtag:32dpp}. For $C$,
use the registered latches to set stocks
to zero, keep work below the cap and apply the one-packet and single-impact operations on
separate matched shells in the single slot, with identical
pre-snapshot debits. Each impact changes a site label
without importing material. In $X$ use \eqref{d:vtag:37f}. The whole-system event monitor is
separate. For each raw configuration use \eqref{d:vtag:32dp} and \eqref{d:vtag:32d}
on its feasible interventions. Group identical restrictions to
the current raw input by comparing their finite codes.

At that input, all members
of a group correspond to the
same physical experiment. Keep the original multiplicity in \eqref{d:vtag:32d}. The local
binary comparison in each separate probe fixture has the
two wirings just specified. Other configurations, including
the current demand, the guarded write channel and calibration
probes, provide no additional independent disconnection at
that fixture. The tests compare the installed wiring
with its opposite in both orders. For the two continuous controls
enumerate both columns in raw order. Associate a
fixture with the observed response to forced contact
settings by the same coded interventions. The port reports the amplitude
of the two-detent control
and its installed position. No protected axis is supplied. Before commitment, require a
positive effect on continuation, separate validation, and an independent
nonzero sensitivity row. The rank test retains only independent
rows up to capacity in lexicographic order. Permuting the physical ports or interchanging the contexts merely permutes the data. The controller learns both the causal sign and which column to protect. A port name alone cannot qualify a configuration for admission.

\noindent\textit{The access restriction is physical.} 
The capped store in $X$ reports only the total. During testing, the high store
pays a fixed maximum prefix charge
as in \eqref{d:vtag:37}, with the corresponding elapsed exposure.
The reserved circuit runs a clocked dummy load in place of
each unused instruction, even when a subroutine aborts.
Transfer and maintenance are still charged separately and only
when paid. No measurement of the split between the two stores is returned.
If the stream can switch within a period, its orientation at delivery determines the allocation. A later switch affects subsequent inputs only. Its kernel acts as the identity on the stores already filled. In particular the relevant
hidden state includes the orientation at loading and the present
stream orientation. This prevents a fictitious redistribution
after an unobserved switch. During matched tests the new inputs
follow the physical stream. Under a fixed stream all test loads
match the focal load. We include all disagreements below.

\subsubsection{Paid observation before commitment}
\label{d:V:sec:joint-observation}

Before acting, the controller must assess whether the setting has changed. A comparison can end without a usable result even when the system survives. We include that outcome in the law of the report.

\begin{lem}[Paid diagnosis, including the silent outcome]\label{loc:physics-machines-1000}\label{d:rV76}
\label{d:V:lem:block}
Fix $0<\epsilon<10^{-4}$. Start at the previously installed setting, without a successful probe, observed law, or new record.
Write $B=1$ for a fresh draw opposite that setting and $B=0$ for
a match, locally in this lemma. With finite resources there is
one fixed paid comparison experiment with an observable end signal
$Y\in\{0,1\}$ such that, before any corrective action,
\begin{equation}\label{d:vtag:40}
\begin{gathered}
\Pr(\text{no live decision or }Y\ne b\mid B=b)\le\epsilon
 \quad (b=0,1),\\
\Pr(B\ne y\mid\text{live},Y=y)\le\frac{\epsilon}{1-\epsilon}.
\end{gathered}
\end{equation}
The bounds hold uniformly over all previously stored
traces and both old orientations, even when the rate of
change within a cycle is positive but sufficiently small. Every $Y=1$ is accompanied by a
valid paid release certificate. A reversal with $Y=0$ counts as a
miss, even if a test was interrupted.
\end{lem}

\begin{proof}\label{loc:physics-machines-1021}
The prior challenge mixture gives $u_V>.20$ in $C$ and
$u_V>.48$ in $X$, whereas $u_P<.04$ in both, allowing $.004$
forecast error. Thus the release-assay rule in Section~\ref{d:block:8} (p.~\pageref{d:release:eligibility}) selects exactly one context before any new outcome. With no fresh productive mark, the certified lower bound on failure probability must exceed $.185$. The latched stable context does not trigger a
stage. Both round-robin scheduling and trace
priority select the unique eligible context. No semantic change label is
available. Compare the installed snapshot with
a shadow copy at the other detent in $n$ matched pairs. Randomise their
order using paid private bits. In $C$ the two shells use the
same slot successively. In $X$ they use \eqref{d:vtag:37f}. Given a fixed
physical orientation, their independent local clocks give
\begin{equation}\label{d:vtag:41}
\mathbb E[D_i\mid B=b,\mathcal F^-_i]=(2b-1)d,\qquad
 d=C_R(R_5-R_3)\ \text{or}\ .90R.
\end{equation}
Here $D_i$ is the difference between challenger and incumbent survival in pair $i$, and $\mathcal F^-_i$ records the preceding history. The first value of $d$ applies to the compartment and the second to the exchange pair.
This equality concerns potential
complete tests under the fixed law. Incomplete exposures remain charged and cannot themselves
give a release. Failure of an exposed test member by its
physical horizon is an observed zero, distinct from a missing
observation. Completion of a shell, disconnection of the
monitor, or truncation by focal death cannot turn an incomplete
test into a positive mark.

Start a fresh VCM episode as in Lemma~\ref{d:rV65}. The mixture, hysteresis,
and signed traces are computed on the paid pair stream
by \eqref{d:vtag:26a}, \eqref{d:vtag:26c} and \eqref{d:vtag:26d}. The competing records come from the AFM registry. During the frozen block the registry cannot write to the deployed learner. The monitoring circuit has a
clock, two binary outcome latches, a sticky incomplete flag, a
counter, a signed sum, the bounded traces, and a fixed end
strobe. The actuator controller has no intermediate tap into
these registers. Before the irreversible terminal choice, the
controller receives only one bit from this circuit,
\begin{equation}\label{d:vtag:42}
Y=\mathbf1\{\text{complete block},\ 
     \bar D_n\ge1/24,\ \text{required socket ready}\}.
\end{equation}
We refer to the cases $Y=1$ and $Y=0$ as the high and low lines, respectively. Only an action involving a material spare requires a socket. The socket signals readiness if construction and loading have been paid for and completed, the stage has responded productively and the candidate is present at the strobe. A detent change alone needs no socket.
The end comparator includes the certified mixture check and
the prescribed diagnostic grace. The inequality below shows that neither
check causes further rejection on
numerical grounds on the high branch. The continuing physical clocks during grace
are included in the socket and survival checks.
Both outputs arrive on the same tick. The zero line includes
all timeouts and all incomplete blocks. Unused slots draw the
same reserved work and take the same time.

Starting inventory,
remaining charged work, trace access, and elapsed time therefore
reveal no separate abort flag. Exposure results and internal
failure flags can be read only on the later disposal bus,
after the terminal choice has been latched. Foreground memory
is of fixed occupancy during the experiment. The controller retains all its prior observations in its filtration.
A controller also receiving unthresholded marks or an early
failure interrupt would require different conditional gates.

This is a fixed instrument, realisable with a finite counter
and comparison gates. Its law applies identically during
acquisition and service. If assembly fails, the incomplete reactor remains
isolated until the system pays to clear it. Where a physical input
is consumed only on success, its unused reserved work is
dissipated by a complementary load and unused material remains
in the slot or is exported. Only actual imports are entered.
No action is chosen inside an exposure. On the finer physical
history, \eqref{d:vtag:41} justifies the sequential evidence calculation
\emph{before} any report is selected. In particular, none of the conditional likelihood or confidence claims relies on treating the reported successes as a fresh independent and identically distributed sample.

Fix $0\le\bar\beta\le1/256$ for the matched
fixed-law comparison and its certified deviations. Take $\delta=1/16$ and choose $n$ to satisfy
\eqref{d:vtag:26b} and to be large enough that
$2\exp[-n(.080-1/24)^2/2]<\epsilon/8$.
Whenever $\bar D_n\ge1/24$,
$S_n/n\ge1/24-1/256>\delta/2$, so the one-sided certified
mixture lower bound exceeds $1/\alpha_{\rm rel}$. Under
the matched null the probability of such a release at any
eligible count is at most $\alpha_{\rm rel}$ by \eqref{d:vtag:26}.
The threshold is an additional physical reporting check.
Under either fixed branch, Hoeffding's conditional bound
already proved in \eqref{d:vtag:32dpp} gives misclassification probability
less than $\epsilon/8$ for complete potential pairs.
This uses full potential sequences even if a failed attempt
would suppress the report. It also proves a delay bound at
the declared finite $n$, without conditioning on physical
completion.

In $C$, after a reversal the loaded alternative becomes
productive by the allotted time $t_s$ with probability
$k_H(1-e^{-(k_H+b)t_s})/(k_H+b)$. Choose finite rates so
that the probability of missing this deadline is below
$\epsilon/8$, and keep the corresponding low rate small. Use the same contacts
in operation, so \eqref{d:vtag:3}--\eqref{d:vtag:5} apply. The finite preparation and
maintenance bounds below make the probability of an unintended
incomplete prefix, including premature focal death, less
than $\epsilon/4$ on either branch. When the setting is unchanged, the intended absence
of a productive mark cannot cause a false positive.
For a switching clock of rate $a$ over a fixed interval $D$, couple the
process to the experiment without switching until the first jump and
add $1-e^{-aD}<\epsilon/8$ to the error bound for the entire interval.

This accounts
for arbitrarily many switches, including those between the
two arms and between observation and commitment. The remaining
slack covers the paid evaluation prefix and rounding bounds
below. No fresh-mode assumption is made after an alarm.
Equation~\eqref{d:vtag:40} follows since conditional on either draw, the joint probability of survival and
a correct report is at least $1-\epsilon$, the probability of an
incorrect report is at most $\epsilon$, and the prior is uniform.
\end{proof}

\noindent\textit{Failure partition for \eqref{d:vtag:32s}.}
This construction uses a fixed-duration instrument, including
its complementary load. In a finite-state description let
$U$ denote the index and cause of the first incomplete
elementary operation, with $U=0$ if all finish. Keep the
actual mark and the physical state, including the partly
filled slot, in each substochastic kernel $K_{y,u}$.
For premature absorption use a separate cemetery column.
Then $K_y=\sum_u K_{y,u}$ on the live rows. For example, let $\nu$ be the initial row, $P_{\rm keep}$ the continuation law for retaining the installed setting and $v_k$ the terminal margin. Conditional on a live but silent report, the mean margin is
\[
 \frac{\sum_u\nu K_{0,u}P_{\rm keep}v_k}
      {\sum_u\nu K_{0,u}\mathbf1}
\]
with $\dagger$ restored at value $-1$ in the terminal
propagator. The conditional mean thus accounts for an empty
socket, a late quench, an incomplete pair, a
lost readout and an interrupted grace interval. Failure of any required step suppresses the high output even if the intermediate score is high.
The circuit either emits the final strobe or fails irreversibly. Its
foreground abort and live timeout kernels in \eqref{d:vtag:32s}
are therefore zero. Silence completes the instruction
to retain the incumbent.
In particular, completion of the \emph{instrument} does
not certify completion of its assay. If $U$ is separately
reported, it must index leaves in \eqref{d:vtag:32t}. This proof would
then fail, for example during a complete blackout independent of
the mode, with equal prior probabilities in $X$.

The foreground controller can only start the instrument and read the completed strobe. The finite sequence of clocked writes implements a single measurement. No paid channel makes the intermediate marks available for choosing further experiments or terminal actions.
The release ledger records the
threshold certificate on the same tick. The data bus remains closed until the command
is committed, even if an interrupt occurs.

All candidate tests and diagnostic grace steps
are predeclared at a fixed clock resolution.
For a positive report take the threshold crossing
at the last eligible comparison count and reserve
a positive, fixed number of further diagnostic
ticks with no new exposed outcomes before release.
Equivalently, keep an earlier crossing in diagnostic
status through that last count and require the
same final threshold. Use the allocated extra
ticks also on the low branch. This is a conservative
release rule. A transient earlier crossing alone
is insufficient. Since \eqref{d:vtag:26b} gives a factor of two in
reserve at the threshold on the high event, the finite
sum and the lower mixture bound can be checked by
outward rational intervals before the strobe.
The score and count do not require representing
an unbounded exponential as a floating-point
number.

The proof of \eqref{d:vtag:40} gives a bound for the physical design. The learner
uses paid joint-frequency bounds below, or the marked kernel
\eqref{d:vtag:17n}. For example, retain the load mark in the hidden state of $X$ and write
\[
 K_{y}(i,j)=\Pr(Y=y,\text{ live},e_{\rm end}=j\mid e_{\rm start}=i).
\] Its updated distribution is $\nu K_y/(\nu K_y\mathbf1)$.
A missed test contributes to $K_0$, including its actual cost.
No label from $i$ or $j$ is an input. An independent next
input gives the new prior by multiplication by the physical
transition matrix. Select any $m$ periods using information available at their starts. A period never reached contributes zero. If $I_t$ indicates selection at period $t$ and $E_t$
denotes a wrong report or loss before the report, \eqref{d:vtag:40} gives $\Pr(\bigcup_t\{I_t=1,E_t\})\le\sum_t\E[I_t\mathbf1_{E_t}]\le\epsilon\sum_t\E I_t\le m\epsilon$ by conditioning
at the starts. This includes the first $m$ periods and adaptive choices. For conditioning on an event $G$ of positive probability, such as reaching the last period, division gives the bound $\min(1,m\epsilon/\Pr(G))$. Conditioning can substantially change this bound. If only a wrong first report prompts a second trial, conditional on that trial the first report is certainly wrong. Selecting a period because its report was wrong would invalidate this calculation. For example, in two independent trials with error probability $\epsilon$, the probability of at
least one failure is $2\epsilon-\epsilon^2$. More specifically, the probability of reaching $j$ successive
attempts with the same discrepancy and missing each is at
most $\epsilon^j$ for the fixed discrepant orientation and
fresh potential trials. Death is never counted as a recovery.
For an external switch during the final part of a period one
must include the wait to the next load.

The same first-block bound then applies
if the changed orientation persists
throughout the next complete exposure. For the stationary family with
repeated draws, the target is the new load in each
period. The block bound in \eqref{d:vtag:17p}--\eqref{d:vtag:17r} still holds when
switches occur during sensing. There is no uniform response
time against switches with indistinguishable histories.

\noindent\textit{Statistical scope of the release.} 
The proposed episodic statistic on an existing AFM record
restarts only after the system has paid to close the preceding episode,
including on the zero line. Stored AFM evidence, anchor, sketch
and traces survive. A conflicting report authorises the
end-of-round release of the identified segment, with the
predetermined grace check. The new protected update belongs
to the next round. The signal is never used to fit a challenger
on its own sample. The AFM reopening increment, mixture process and error guarantee \citep{adaptAFM} apply directly to the first continuing segment
under the predictable conditional null. Later episodes use
the independently proved physical lifetime allocation below.
For changing laws we compare entire paths to a no-switch
path, as in \eqref{d:vtag:32al}. We do not treat a switch as an arbitrarily small
conditional bias once the history reveals it.

\subsubsection{When the accepted update reverses the setting}
\label{d:V:sec:joint-step}

The report can justify a change only if protection still allows the actuator to reach the other setting. The next calculation connects a small error in the estimated gradient to this finite movement.

\begin{thm}[An accepted update after a reversal]\label{loc:physics-machines-1243}\label{d:rV77}
\label{d:V:thm:step}
Use the stored post-report response enclosures constructed
in Section~\ref{d:V:sec:joint-funding} below. For either prior
orientation, on the high line of \eqref{d:vtag:42} the selected correction
takes $(0,s)$ to $(0,-s)$ in one admitted persistent update.
The stable record stays protected. Both lines of the paid
program satisfy every conditional margin in \eqref{d:vtag:32t}. On the
high line the correction passes \eqref{d:vtag:32f} with strict slack.
\end{thm}
\begin{proof}\label{loc:physics-machines-1253}
First consider the central physical parameter values with zero
additional switching rate and arbitrarily accurate finite calibration. The slack in the inequalities
determines the precision required
of the funded calibration. Write $p_*$ for the probability of a
mismatch on the high line and $p_0$ for the probability of
a match on the low line. By \eqref{d:vtag:40} both exceed $.999$.
We use strict estimates below that persist when either
probability is above $.995$ and the remaining response
errors are sufficiently small.

In $C$ use the paid full work reading following \eqref{d:vtag:1}.
The same kernel evaluates both the short counterfactual
forecast and the terminal window, with different arguments. The baseline
forecast starts just as in \eqref{d:vtag:32af}, with both unresolved
stocks at one. Use the exact baseline for the expansion, or covered margin widths at most $\Delta^2$ as in Lemma~\ref{d:rV54}. Its four derivatives are used in \eqref{d:vtag:32aj}.
The terminal gate also computes the full physical outcome
including the deadline, handoff and all subsequent debits
within $H$. There is no intervening unobserved repair.
In the order work, constructor, first damage and second damage, the leading shortfall coefficients
from \eqref{d:vtag:32ag} are
\[
 a_w=(50+\bar r_2)/1000+(2+d_C)(1+m_W),\quad
 a_c=4+2d_C,\quad 0,\quad
 a_d=3+3d_C/2-\bar r_2/2,
\]
where $\bar r_2\in[3,5]$ is the mean second repair rate under the conditional law. Thus $a_w<4.1$,
$a_d\ge1/2$ for the small constructor hazards here.
The first damage shortfall is zero because
the gap before clipping is strictly negative. With $A=a_w+a_c+a_d$ and $u$ from \eqref{d:vtag:32e},
\begin{equation}\label{d:vtag:43}
\frac{A}{u\Delta}(g_1^\star,s g_2^\star)
 =
 \left(\frac{a_w}{1000},
 (2p_*-1)\left(\frac{a_d}{2}-\frac{a_w}{1000}\right)\right)
 +O(\Delta).
\end{equation}
The two strict signs and ratio $|g_1^\star/g_2^\star|<.03$
hold for small fixed $\Delta>0$. The same choice works for
all sufficiently large $W$. Indeed, both repair debits
remain below the guard, the short-window generator has bounded absolute row
sums on the entire parameter ball, its first three derivatives
are bounded independently of $W$, and $\|v\|_\infty\le1$.
Termwise differentiation of the exponential series gives
a uniform remainder. Rapid preparation and
refill are disabled in this counterfactual window. Choosing
$b_i/(W+2)$ in a small interval around $.001$ also works.
This order of choices avoids requiring the sample size to
resolve a vanishing $1/W$ signal using work drawn from $W$.
A stationary input rate in the short window and the enabled
fill reaction in the refill phase are distinct guarded
transitions. No rate estimate from one is pooled with the other.

In $X$ the installed setting assigns the
viable action, on reversal, probability $.05$. For the high line, write $A_{\rm opp}$
and $A_{\rm old}$ for the weighted sums in \eqref{d:vtag:37c}.
They lie between $u$ and $2u$. Since
$p'(\pm1)=.95(.05)\log 19>.139$,
\begin{equation}\label{d:vtag:44}
\begin{gathered}
s g_2^\star=R p'(s)
 [p_* A_{\rm opp}-(1-p_*)A_{\rm old}]> .13u,\\
0<-g_1^\star=R'
 [.05p_* A_{\rm opp}+.95(1-p_*)A_{\rm old}]<.00014u .
\end{gathered}
\end{equation}
Indeed $p'(s)=.0475\log 19>.139$. The lower estimate $.998(.139)(.995-.010)>.136$ and upper estimate $.0012(2)(.05\cdot.995+.95\cdot.005)<.00014$ use the same fixed posterior. When differentiating with respect to the actuator setting after diagnosis, we hold the distribution of reports fixed. Varying the earlier acquisition as well would add the derivative of its mixture weights.
All four weights are positive in $X$. The mixture includes the matched branch,
on which both outcomes are possible. Here
$R'/R\le.0012$ at the installed setting. Actual actuation
uses the stored affine surrogate, never a hidden sign. With
outward errors in \eqref{d:vtag:32ao} below one tenth of the smaller
strict magnitude in \eqref{d:vtag:43} and \eqref{d:vtag:44}, including perturbation of the
weights by \eqref{d:vtag:32anp}, one obtains in both cases
\begin{equation}\label{d:vtag:45}
s\widehat g_2>0,\quad
 0<|\widehat g_1/\widehat g_2|<1/10.
\end{equation}
The simultaneous error includes any transfer terms. The
estimate of the physical response at the other detent is a
separate paid endpoint measurement. Using a tangent line over
the entire detent interval to certify survival could fail.

\noindent\textit{AFM admission and memory.} 
At the intact orientation the matched effects calculated
above exceed $.080$. Require widths and physical transfer
allowances in \eqref{d:vtag:32d} small enough that
$2a_{r,n}+2\bar\beta_{r,n}<.07$. Run the paid syntax
screen and then a distinct finite private fit. The private optimiser compares the empirical
survival loss of a stored copy of the
current output with that of the disconnected
output or the output at the other detent. A fixed code order breaks ties. A candidate for
this commitment must win with the current vector. Before a fresh validation block,
freeze the entire fitted
snapshot, including the shield. Because of the separation, a finite block suffices
to make the fitting error arbitrarily small by \eqref{d:vtag:32dpp}.
Set $\tau_{\rm risk}=.20$. All four intact validation
risks in their respective latched contexts are less than
$.18$. The mismatched $V$ risks exceed $.24$ in $C$ and
$.94$ in $X$. For each fresh validation allocation $\alpha_v$,
let $\bar L_m$ be the average of $m$ new losses $L_i=1-Y_{{\rm surv},i}$. Use the upper bound
\begin{equation}\label{d:vtag:46}
U_m=\bar L_m+
 \sqrt{\log(\pi^2m^2/(6\alpha_v))/(2m)}.
\end{equation}
Check at registered batch endpoints and stop at the first
certified crossing, or reject at the finite cap. This is
the AFM consolidation test \citep{adaptAFM}. Conditional means are
predictable for the frozen candidate. Hoeffding's one-sided
bound gives error $6\alpha_v/(\pi^2m^2)$ at $m$ and
summing proves the assertion even with optional termination.
A validation rejection never creates a record. Choose the
final radius and upper-tail deviation each below $.009$.
Fitting and testing the record leave the deployed state unchanged.
At certification freeze the first bounded validation
references, their outputs and anchor. Each block has one public input
configuration. Repetitions give
the same two-component output. Choose a perfect-square
evidence capacity and, if desired, one eligible checking count
at that capacity.

The deployed and candidate vectors coincide
on every retained reference, so the activation gap is zero.
Service and commitment occur at that crossing. No stale
or unselected candidate remains pending, and no
privately learned parameter enters the deployed state. A
failed validation, slot check or zero-gap check discards
only the candidate after paid erasure. No fitting overlaps
the later protected write.

At the anchor the complete empirical response is the
vector of the repeated normalised readouts of that
configuration. Implement its recorded finite-precision
behaviour constructor using the paid intercept and row
of \eqref{d:vtag:21b} on the deployed vector, affinely extended at
the anchor. For the physical map use \eqref{d:vtag:21c} and its
separate curvature bound throughout the trust ball.
This distinguishes the stored
AFM derivative from the population derivative of the behaviour map defined after \eqref{d:vtag:32d}.
In the stable fixture the second coefficient is
exactly zero. The same paid test for constancy establishes
this structural property in both interfaces.
Read the finite local guard truth table on isolated
copies by forcing each local route and reading the
actuator contacts and debit permits.

Treat
a missing reading as no certificate. These are dry
mechanical engagement tests with the conversion
clock inhibited. They report the fixed contacts and
local feasibility at the prepared stores, with no
observation of a loaded focal split. A common selector
can remove a disconnected coordinate from the response
if its only channel is latched off, or can sum the
rates of a choice with a common clock, invariant total
rate and identical success consequences on all arms.
These are the two fixed physical interface laws.
In $C$ the protected second site is already satisfied
and the reaction guard is off.

In $X$ both arms
pass the prepaid maintenance guards in the extra-input
fixture and the common clock rate is $\kappa_{\rm clock}$
as specified in \eqref{d:vtag:39}. Only the binary continuation endpoint is
registered there. The final work amounts may differ.
In each case the physical constraints force the derivative to vanish exactly. A small empirical slope alone would be insufficient. All tests are performed on both
fixtures, once per fixed wiring and physical budget,
before any admission, with the read actions, deadlines,
dummy debits and disposal added to \eqref{d:vtag:49}. The intact stable
first derivative is strictly positive in both fixtures
($2C_R\partial_r F(50,1,2)$ or $2R'$).
In the other fixture the derivative with respect to the second coordinate is
nonzero by $\partial_r F>0$ or $p'>0$. Certify both
strict lower bounds by \eqref{d:vtag:21c}. Neither a guard bit
nor an empirical zero admits a record. Positive
survival effect and independent validation are still
required.
The same result holds for the nonlinear physical
readout at the stable address because the first
input and its first shield coefficient stay fixed.

At commitment, stream every normalised row. Reserve at least as
many rows as the evidence count, with an extra empty row before
any shrinkage, and store the complete four-row cache separately.
Hence the sketch Gram error is zero by direct multiplication.
A single AFM rank-two policy uses all nonzero directions.
The two rows span the plane before release, so a protected
update there cannot perform this correction. After the
episode and grace, remove only the conflicting segment and
its node. The remaining Gram matrix is a positive multiple
of $\operatorname{diag}(1,0)$. For the represented affine
constructor, anchor drift, shield transport, compression
and residual spectral charge are zero on $(0,1)$.

For the physical map the same restricted derivative is
identically zero for every first-coordinate setting and
first shield coefficient fixed here. This proves directly
the AFM leakage bound for unit vectors, including
the population restriction. When using the conservative global
curvature and drift bounds from AFM \citep{adaptAFM}, retain
those upper bounds in the charge. With normalised coordinate
$\eta_t=1$, the certified budget is exactly $C_t(s_t^0)$,
and $C_t$ is nondecreasing. Thus either certificate covers
the entire projected reference. No claim is made
that a global curvature bound vanishes.

\noindent\textit{Comparator and full-output transaction.} 
Use availability $I$, $\Pi=\operatorname{diag}(0,1)$,
trust radius $9/4$, and the ordinary scalar rule
$\alpha=2/\|\widehat g\|_\infty$ when the norm
is certified positive. Otherwise abstain. This
same-state choice uses no protected basis and is
unchanged under permutation of the two actuator
ports. On the high line, \eqref{d:vtag:45} gives a denominator of
$|\widehat g_2|$. Thus
\begin{equation}\label{d:vtag:47}
d^0=-\alpha\widehat g,\qquad d=\Pi d^0=(0,-2s),
 \qquad \|d^0\|<2.011<9/4,\qquad \Pi I=\Pi .
\end{equation}
Every reference segment stays in the positive-rate domain
($4-|y|\ge3/4$ in $C$). All endpoint arithmetic for the
stored rational surrogate is exact. The two-sided Taylor
loss constant is zero on both segments. The genuine
comparator gain is $\alpha\|\widehat g\|^2>0$ and the
persistent gain is $\alpha\widehat g_2^2>0$. The exact
fraction $\kappa=1/(1+(\widehat g_1/\widehat g_2)^2)$
exceeds $.99$, verifying the normalised inequality and
every hypothesis used in the AFM bound on persistent gain \citep{adaptAFM}. The loss on
the complete current vector $v$ is
$\widehat\ell_t(v-s_{c,t})$, with the old current residual
frozen. The stable address keeps both outputs by \eqref{d:vtag:32ah}.
Map the four frozen signatures to integer addresses
at least five units apart. Use compact cardinal supports of radius
one in address space.

The other addresses correspond to the released
route, the current context and the actuator. Three two-vector nodes suffice. Coefficients
of magnitude at most three suffice since $s_p=P-\theta$,
$s_c=d^0-d$ at the next update after the current node is cleared, and a newly admitted
route starts at zero. Duplicated validation requests coincide.
Every cardinal function vanishes at the
actuator and at nonmatching guards. These equalities verify the AFM conditions for exact reproduction
at the registered cues \citep{adaptAFM} without requesting two incompatible vectors at one address.

In AFM's normalised notation take $\widehat\lambda=1$.
Then $0\le\alpha\overline L=0\le1$ and the
safe displacement has length $s^0=2$. Its exact
loss drop $2|\widehat g_2|$ exceeds the required
$s^0\|\Pi\widehat g\|/2$. The full endpoint
drop divided by the comparator drop is one,
above the stipulated threshold $.25$. The affine
bounds are fixed on the whole cap before proposing
the step. All comparator probes use the identical
pre-step shield, buffers, private bits and activation
mask, reinstated before the projected proposal.
Allocate guard capacity for the entire fixed
address list. The sole policy has normalised weight
one both before and after the
calculation of the frontier loss. Compute and charge that loss,
the blocked fraction and realised importance
at every invoked update. The newly observed importance plays no part in choosing the projection rank. The coefficients of the empirical behaviour rows stay fixed on each segment.

Before a foreground update, reserve and pay for temporary memory to hold the release ledger, endpoint, predicted costs and checks. On rejection, restore the predictive state, including the random state and shields. The work already spent and the attempted update remain in the accounts. For every entry in the admitted library a high report implies that all numerical and work tests pass. Between that report and the fixed-duration digital commit, physical survival is the only remaining source of randomness. A missed analogue preparation is
already in \eqref{d:vtag:42}. Physical actuation after commitment can fail. The
score uses its actual probability of success. After the
current endpoint is served, the paid erasure procedure checks that no
outstanding request refers to it and preserves
both the stable vector and the guards.

Only then may the controller begin fitting a new route. Use \eqref{d:vtag:32ak} with the actual retained slope and
gradient for every productive update. Select the sole
policy before gradient disclosure. Its positive trace
weights never change the span. All retained AFM exponential moving averages stay
in $[0,1]$ and signed priorities in their bounded intervals.
Rounded traces give exactly the same routing and projectors
when only one context is eligible, including ties. The proof uses
neither a regret bound for the moving averages nor a structural-module theorem. Only a newly admitted
segment starts at zero.

\noindent\textit{Terminal margins and comparison with the baseline.} 
In $X$, evaluate the margins immediately after maintenance and before decay,
as in Theorem~\ref{d:rV72}. In $C$, use the mandatory
function deadline, before new damage is loaded. Apply
the same $H$ within each comparison, with all earlier
actions padded at real work and time cost. The next subsection accounts for the additional
time and cost of returning to the ready state.
For $C$, take the probability of a matched functional
reaction above $.999$, of a mismatched one below $.001$
and the product of the other required post-report
completion and survival factors above $.995$ on the
matched path, apart from the two repairs. These bounds
are obtained by \eqref{d:vtag:11} and the funding construction below.

On the high line, the combined action therefore has
survival above $.995^2(.999)(.815)>.80$. Even if all other operations
succeed at no cost, survival
under CR alone is below $.737+.005<.75$. Without promotion,
either parameter gives at most $.001+.005<.01$.
On the low line, retaining the incumbent
gives a survival probability above $.80$ by the same matched bound and posterior.
This probability accounts for missed reversals. As long as the old route remains protected, no nontrivial correction improves on the old setting there. Post-commit candidate
loss and failed catalytic operation contribute zero to
the lower success bound. Keep total charged work
from the full readout at the ready state to the endpoint below
$.1(W+2)$, including both repairs. Each successful
margin is then at least $.85$ for large $W$, hence
each physical mean is at least $1.85(.80)-1=.48$.

For $X$ use a high-store debit at most $K$ under
\eqref{d:vtag:37g}. On an actual reversal, the newly aligned detent
has $q_e=.95$ and the old one has $q_e=.05$.
On the high line, survival with the aligned detent exceeds
$.995(.998)(.95)>.943$ before the small additional
error allowance, whereas survival with the old detent is below $.055$.
On the low line, the same lower bound
applies to the unchanged detent. By \eqref{d:vtag:37g} the least surviving margin
exceeds $.1$, so even a lower survival bound $.93$
gives all four mean margins above $.023$.
In each domain use certified total outward error below
$.004$ per reported survival and margin including
changes inside the period. Thus no margin is inferred
from the constructor alone. In particular an actual
reversal followed by a silent report still has its
old, low chance of success. Its entire mass occurs
in the low-line conditional mean and the unconditional
program value.

\noindent\textit{Survival of the incumbent after a refused replacement.} 
On a low report we must also compare retention with a replacement attempt that automatically falls back to the incumbent if the rear socket is empty. Even if the alternate rarely succeeds, the incumbent may still provide service. We therefore include both outcomes in the comparison. Choose the internal report error in \eqref{d:vtag:40}
below $10^{-6}$ and also below the requested $\epsilon$.
Use equal positive test and demand windows, and choose
the lower catalytic conversion probability between
$.00035$ and $.00045$ in both windows. The continuous
race law increases from zero to one. The choices exist
by \eqref{d:vtag:11} and persist after a small positive relaxation
in \eqref{d:vtag:54}. Keep the high rate as before. These conditions
are compatible with $V(k_L)<.001$. Use the jump bounds to keep the
probability of failure of the other
required socket preparation below $10^{-6}$. Keep the probability of
another switch before demand below $10^{-7}$. For the alternative involving a material
trial, condition out the additional independent
exposure before making this comparison.

When the setting is unchanged, at least
$.00035-3\cdot10^{-6}$ of the paths have a productive rear contact, a
complete instrument on the low line and an operative
pulse mechanism at the strobe. The terms subtracted bound the probabilities
of missed preparation, a rare positive
report, a switch and premature loss, using the
separate allocations in \eqref{d:vtag:40}. The probability of this
event conditional on a live low report exceeds
$.00030$ even after allowing the other input.
Indeed, for prior probability $p_s\ge1/2$ of no change, the denominator
is at most $p_s+(1-p_s)10^{-6}$ and the numerator
is at least $p_s(.00035-3\cdot10^{-6})$. For such a socket, choose a conditional
pulse completion probability above
$.99$ as in \eqref{d:vtag:55}. The probability of meeting the old functional demand,
including both repairs, exceeds $.80$, whereas the
probability of service with the wrong tip is below $.001$. The
remaining clocks after the strobe are fresh. In particular, conditioning on
the old assembly leaves the outcome
of future service uncertain.

To compare attempts, couple the same post-report
clocks on the paths where the old role is retained.
Use identical padding through the demand, with
reserve above both work guards. When the setting is unchanged,
there is no benefit from changing only the detent,
because its repair success drops from $R_5$ to
$R_3$. A pulse that fails to move the candidate
can retain the entire incumbent path. A pulse that
moves it on the indicated event loses the matched
service advantage. For an upper bound on the benefit of the pulse, credit
it with every unmatched path and any extra loss from
retaining the incumbent. Pad both disposal schedules and
disable further fuel input. The same jump-group bound
then allows us to keep this extra loss below $10^{-5}$.
Given silence, the posterior probability of
a mismatch or intervening switch is below $4\cdot10^{-6}$ for
the fair, threatened and quiet frames. Thus the
survival loss from an executable replacement command,
even with automatic fallback, is at least
\[
 (.00030)(.99)(.80-.001)-4\cdot10^{-6}-10^{-5}
 > .00022 .
\]
This covers both commands,
with and without retuning. Each drives every ready contact with the
same pulse. If the guard rejects a command on the entire line, the controller retains the incumbent. It cannot single out a subset of observations using an intermediate score it cannot read. Use outward errors below
$.00004$ for each of these comparisons. We impose this tighter
calibration requirement
before fixing capacities. In particular an unfavourable
assay never implies death by definition.

To relate the directional test \eqref{d:vtag:22} to this computation,
use its registered full action $u$ (promotion in $C$,
routing in $X$), from the paid post-report state.
With fixed per-action debits, successes give fixed
terminal stocks if no refuelling takes place during
the challenge. The conditional mean is of the form
$-1+(1+v_k^{\rm alive})S$ on each physical branch.
For $C$, $s\partial_y S<0$ on the high line by
\eqref{d:vtag:32j} and the strict positivity of $\partial_r F$,
with the opposite contribution bounded by the
mismatched catalytic factor. For $X$ the same
inequality follows from \eqref{d:vtag:39} and the branch weights
in \eqref{d:vtag:44}, separately for each $1+v_k^{\rm alive}\in[1,2]$.
These derivatives hold uniformly along the projected
segment since $p'>0$ on $[-1,1]$ and
$\partial_r F>0$ on $[3,5]$.

Conditional completion
time within the action does not change successful
stocks, since the windows are padded and repairs
debit once. Action failure paths on which the old
mechanism nevertheless succeeds can be included by
perturbation of their finite kernels. Their probabilities
and derivatives tend uniformly to zero as the auxiliary
failure rates decrease and installation finishes reliably,
by the same independent clock coupling, with the
bounded derivative of the subsequent response.
Thus \eqref{d:vtag:21c} on these terminal rows certifies \eqref{d:vtag:22}
with $\gamma=\min_k(\widehat Jd)_k>0$.
This checks the terminal physical consequences of the
\emph{same} step obtained from \eqref{d:vtag:43} or
\eqref{d:vtag:44}. The four-row forecast remains the
objective and is not replaced by the terminal Jacobian.

If a single curvature bound is
too coarse in \eqref{d:vtag:23}, subdivide the reference segment for
the check alone. With $m$ equal parts the total quadratic
remainder is at most $L\|d\|^2/(2m)$, and the total
derivative error is at most $\max_i\epsilon_i\|d\|$.
The segment minimum is positive, so finite precision
and finite $m$ suffice. Charge the real endpoint
overhead once as in \eqref{d:vtag:24}. The directly measured
full-action inequalities above already include it.
No intermediate parameter is deployed or required to
pass a different acceptance test.
\end{proof}

\subsubsection{Acquisition, clocks and the common work account}
\label{d:V:sec:joint-funding}

The decision rule assumes that the response intervals are available. We show how to obtain them in advance and how the same finite store and clock support repeated use.

\begin{lem}[Joint funding of acquisition and repeated use]\label{loc:physics-machines-1723}\label{d:rV78}
\label{d:V:lem:funded}
A single finite choice of trial counts, rational bounds, memory, clock and resource limits suffices to fund acquisition and repeated use in both interfaces.
The inequalities in Lemma~\ref{d:V:lem:block} and
Theorem~\ref{d:V:thm:step} hold together on a nonempty
relatively open set of continuous physical parameters at
fixed integer resources. The acquisition probability and
the per-attempt lower bounds include the unsuccessful
attempts.
\end{lem}
\begin{proof}\label{loc:physics-machines-1735}
The same resources must meet all the accuracy requirements at once, so the order of choices matters. Replace the requested report tolerance by $\min(\epsilon/2,10^{-7})$
throughout the construction, including \eqref{d:vtag:39}--\eqref{d:vtag:42},
\eqref{d:vtag:48}, \eqref{d:vtag:60} and the extra clock allocation. Write
$\epsilon$ for that smaller design tolerance below.
It implies every stated bound at the requested tolerance.

\noindent\textit{Clock, confidence and physical accuracy.} 
In every operating cycle, expose the installed
constructor to the same unavoidable holding hazard before
the report, even in cycles with no new record. Choose its
integrated hazard in $(\epsilon/128,\epsilon/64)$.
Put $\bar s=1-\epsilon/256$.
Then $e^{-\epsilon/128}<\bar s<1$. This exposure
is distinct from the test-member exposure. In $C$ all other
foreground dwell hazards during sensing can be made
smaller independently. In $X$ this is the prefix portion
of \eqref{d:vtag:39} itself, counted only once.
Let $\eta$ be the declared lifetime error target.
Allocate $\eta/4$ to initialisation and the following amount to each cycle reached,
\begin{equation}\label{d:vtag:48}
b_*=\min\{\eta(1-\bar s)/4,\epsilon/32\}.
\end{equation}
Split $b_*$ equally among release, admission, fit,
validation, monitored enclosure failures, arithmetic
safeguards, change and a reserve. Before collecting data, divide each
statistical allocation among the finitely many
addresses, syntactic groups and arms. The allocation applies conditional
on reaching the cycle, without a random error denominator.
The sum of these unconditional errors is at most
$\eta/4+b_*/(1-\bar s)$ since the chance of reaching
the $i$th operating attempt is bounded by $\bar s^{i-1}$.
Multiple proposals in one attempt use preallocated
subshares. A second operating attempt
cannot start during acquisition. This gives VCM a bound valid at any stopping time, including validation. We treat separately the AFM requirement for deterministically summable error levels on a stream that never terminates.

\emph{Statistical allocations at the AFM interface.}
For a predeclared horizon of $r$ returns take each
cycle's suballocation also below $\eta/(8r)$,
before computing any counts. Split over every
candidate, staleness and first-segment reopening
test, including unsuccessful calls, as for \eqref{d:vtag:48}.
The number of fitting opportunities
per frame has a fixed upper bound. Thus the AFM levels on this finite horizon sum to at most their allocated share. This choice
does not change during operation. Use \eqref{d:vtag:46} at
the single predeclared final batch endpoint,
freeze the entire bounded block at first crossing,
allocate the separate staleness statistic and
commit immediately at the predeclared zero
activation gap. The latter statistic has no
intervening outcome before commitment. No
candidate waits for another transfer round.

The same physical rule also admits a
summable ex ante error allocation over \emph{all} returns.
For a reached-call share $\gamma$ preassign
$\gamma_i=\gamma\bar s^{i-1}$ to potential
cycle $i$. To see why the conditional threshold
is fixed, let $A_i$ denote the event that the process reaches that cycle.
The process $\mathbf1_{A_i}/\bar s^{i-1}$
at cycle entries is a supermartingale,
starting at one. Stop it at $i$ and continue
on that branch with the conditional test
supermartingale, starting from one, for the fixed
test. Set wealth to zero on death. By iterated
conditional expectation the product remains a
nonnegative supermartingale starting from one. Its crossing of $1/\gamma_i$
on the reached branch is exactly the
local crossing of $1/\gamma$. For \eqref{d:vtag:46} the
same proof uses the fixed-count Hoeffding
test at each $m$ with share
$6\gamma_i/(\pi^2m^2)$ and sums those
shares. Thus the pre-exposure allocation
is summable, without storing the cycle index.
The argument uses the physical risk of termination. On a stream with no mortality, constant conditional levels would violate deterministic summability. We therefore do not invoke an unlimited-stream AFM theorem here.

Choose $n$ by \eqref{d:vtag:40}--\eqref{d:vtag:42}, with $\alpha_{\rm rel}$
from \eqref{d:vtag:48}, and fixed finite grace. Choose the causality,
fit and independent validation counts for $V$ using
\eqref{d:vtag:32d},\eqref{d:vtag:46} and their strict gaps. For the correct orientation, the same concentration
inequalities keep the rejection probability
of each block below its assigned share if
the fixed final count is sufficiently large. At a reversal
the mismatched incumbent has the opposite effect. Fresh admission data exclude pre-switch
validation marks and samples
selected for successful outcomes. Counts are fixed using
strict coarse bounds on the displayed gaps. They can be
chosen identically in both systems. Choose the common
short $\Delta$ in \eqref{d:vtag:43}, using an outward Taylor bound.

The forecast window is a registered physical exposure code.
Use the same formula \eqref{d:vtag:32e} at that exposure, with full
action horizon $H$ in \eqref{d:vtag:32f}. In $X$ the exposure is the
one-period endpoint. In $C$ it is the short unresolved
repair exposure \eqref{d:vtag:32af}. Both can be supplied as a finite
list of clock readings. Select the first registered reading
with the certified two signs, displacement, and complete
terminal gate, including the cost of every reading tried.
Use the observed detent displacement to test the
sign of the proposed step. No population derivative
or mode label selects the exposure. A short repair
exposure is physically enabled by the pending damage
clocks in $C$. An early reading in $X$ before routing
and maintenance cannot certify a route slope.
Conversely in $C$ test the short exposure before
the terminal one. Scanning exposures in increasing order of duration
therefore yields a certified entry for either interface.

\noindent\textit{Finite physical schedules.} 
Reserve one time slot for each prescribed operation.
A required single jump of rate $\lambda$ in time $t$
misses its slot with probability $e^{-\lambda t}$.
A chain of $m$ such fills in $m$ equal subslots fails
with probability at most $m e^{-\lambda t/m}$.
For $J$ required jump groups and error allowance $z$,
use $\lambda t/m>\log(2Jm/z)$, and bound total
unwanted integrated hazard outside the scored races by
$z/2$. This gives failure probability at most $z$ by
a union bound. In the scored assays, phase-specific exposure,
competition and timeouts still follow
\eqref{d:vtag:3},\eqref{d:vtag:11},\eqref{d:vtag:32af},\eqref{d:vtag:37}. For compulsory processing use
positive fixed instruction times with a preallocated
worst-case circuit length. Long and short paths are
padded. A timeout uses the remaining isolation and
disposal schedule. A candidate lost before delivery
contributes the true loss or incumbent branch of \eqref{d:vtag:1}.
Dead states and their occupied slots are retained in
the balances. Choose auxiliary errors below the
subshares of $\epsilon/4$ used in \eqref{d:vtag:40}, and below
$.001$ for each complete post-report schedule, by
splitting over its finitely many groups.

In $X$ reserve a duration $T>2$ before the strobe
and a further $T$ before the action clock. Increase
$T$ to hold the $n$ pairs in the first part and
the entire successor $V$ fit, isolation, validation,
endpoint service and cleanup in the second. Test
contexts $P,V$ have a fixed short local prefix and a
unit challenge, with the same clock law in focal and
test versions of those contexts. They do not recursively
execute the entire monitoring program. Only a
full-action calibration needs the longer post-report
context. Choose $\mu_0T\in(\epsilon/128,\epsilon/64)$.
The original prefix factor is
$e^{-\mu_0T}e^{-\mu_0(T+1)}$.
After the strobe, only the second factor enters the
conditional $R$.

In \eqref{d:vtag:44} its log derivative lies
between $\epsilon/128$ and $.0012$. Thus the gap in the
first component required for the foreground update has
a positive lower bound independent of the number of
work packets. Route readmission uses the fixed short
context. Its second slope and causal gap have uniform
lower bounds independent of $T$. The stable first
row can be arbitrarily small at the short exposure.
Its calibration and commitment occur only at
initialisation, after $T$ is fixed. At each new
route admission measure the row anew by the same
two-sided perturbations on matched copies in
that frame. For its first component in $X$ an
interval containing zero is allowed.

Only its
second component must exclude zero for the two-row
rank test. In the short fixture the derivative with respect
to the second coordinate has magnitude $2R p'(\pm1)>.27$
at the detents and remains above $.27$ nearby. Fix its accuracy and the
nonzero $C$ route tolerance before choosing $T$.
Bounds on third derivatives there are uniform for
$\mu_0T$ in the stated interval. Thus the new measurements fit
within the finite interval $T$. Only the
post-report action and forecast surfaces, indexed
by the two detents and observed reports, are reused
under the stationary joint law. For $C$ place the
post-handoff fit after actual catalytic success and
apparatus renewal, using the same routine after the
actuator and required successor are available.

If the socket is unavailable,
admission fails. In $X$
there is no constitutive socket, so admission follows
the served AFM write and precedes the final maintenance
clock. Fitting leaves the target setting unchanged. Once latched, the terminal
action proceeds even
if admission fails. A rejection precludes credit for a successful return. Holding the actuator fixed while
learning a later record prevents an unobserved change
of the terminal action law.

For $C$ the post-evaluation read and refill precede
the protected decision. Use the independent expenditure
monitor of \eqref{d:vtag:1}. To avoid disclosing a late noncompletion
after the report, arm and complete the readout in the
prepaid prefix before the strobe. Alternatively, the scheduled debits
since the previous paid full reading
determine the work spent exactly. In the
latter case pad the foreground debit and keep the
receipt. The prior baseline at the cap is computed
as a counterfactual from the monitored cap state,
and all actual intervening debits are charged to the
terminal kernels.

With an actual last refill, latch
the cap, disable further fuel and hold the readout
until the common tick. No unresolved damage demand
starts before the terminal challenge. A readout or refill timeout suppresses
the high line. The unused load still
incurs the usual charge for an abort. In all cases reserve
the full fallback budget independently of successful
refilling. Do not expose a timeout flag or a new
work read until after commitment. If the high line requires a successful refill, the cap reading must be certified on that line. No posterior about the hidden
reaction law is obtained from a missing final
report.

\noindent\textit{Observation and calibration when the regime is hidden.} 
Initial passive operation provides a finite grace period
with repeated independent input challenges at the protected
ports. The incumbent continues the old indispensable task
and pays its upkeep. A fresh operational challenge is
drawn only after this period. There is no control over
which orientation a protected input receives. During the unprotected initialisation
prefix, apply the same deterministic
encoding and then replay and
freeze the bounded port references. Store unit coordinate vectors of the
distinct observable fixture codes as signatures, with
frozen centroids and assignment radius $1/4$. In signature
space the distance is zero for identical codes and
$\sqrt2$ for distinct codes. This supplies the observable
separation in AFM without a new route inferred from a
contradictory outcome. Fixed fixture inputs include
observable action settings. Hidden orientation is
neither encoded nor supplied as a prior.

\paragraph{What a private trial measures.}
For each old detent and each legal intervention, run the monitor
on a fresh input. Set the private detent in advance and pay the
same prefix, clock windows and work as in service. Observe the
live report. Force the prescribed action, recording survival
and all four terminal registers. In a separate series perturb
the forecast or terminal copy \emph{after} the report, as in
\eqref{d:vtag:21e}--\eqref{d:vtag:21h} for $C$ and
\eqref{d:vtag:37f} for $X$. This order holds the law of the past
fixed when taking a derivative. A pulse controls a detent or an
occupied role. It cannot change the hidden input.

The monitor occupies the test slots in sequence. Use a fresh
shell in the freed slot for the final exposure. For $X$ obtain
a fresh matched load from the same stream and charge the same
prefix debits. For $C$ the variant-copy reaction can prepare
either candidate before the report with common duration and price.
Retain production failures. A shadow computation reserves the
same time and work as the selected action, including a failed
write. Record each terminal failure and vacate the slot before
the next input. This supplies joint access as required by
Lemma~\ref{d:rV11}, subject to the foreground survival and
preparation charges below. The private intervention needs
neither prior acceptance of an update nor a prediction of the
whole program's value.

For report $y$, let $J=\Ind{\text{live},Y=y}$. Store $J$ and
$JZ$ for each bounded reading $|Z|\le1$. A terminal death after
a live report has survival zero and each signed margin $-1$.
If a reading is missing, keep $J$, enter zero for that numerator
and mark it missing. Considering the two extremes bounds the change in the numerator mean by the probability of a missing reading with $J=1$. Enclose abort,
timeout and missing probabilities by the same procedure as
the other means. If the foreground individual dies, no later estimates are available. Potential observations on those histories serve only to bound the error of actual readouts.

To see the conditioning explicitly, let $M,N$ be the
probabilities of this live report under the congruent and
opposite draws, respectively. On the high line the congruent
draw is a reversal. Under the fair prior, the eligible probability mass is
$(M+N)/2$ and the weight of the congruent input is $M/(M+N)$.
Indeed, multiplying these two expressions recovers $M/2$, and
the complementary product gives $N/2$. For conditional
post-report means $z_+,z_-$ the ratio is therefore
\begin{equation}\label{learn:commission}
 \frac{\E[JZ]}{\E J}=\frac{M z_+ + N z_-}{M+N}.
\end{equation}
An input of zero joint mass contributes zero. There is no
conditioning on a successful return. The lower bound on
$\E J$ is $(1-\epsilon)/2$ in \eqref{d:vtag:40}. In the additional
threatened and fair
trials of Sections~\ref{d:V:sec:virtual-joined} and
\ref{d:V:sec:intervention} it is at least
$.35(.84)(1-\epsilon)>.25$. A quiet frame with only a direct
option needs no two-report denominator. For the optional
uncommitted quiet comparison use the smaller lower bound
in Section~\ref{d:V:sec:intervention}.

\paragraph{Joint calibration of the two decisions.}
A sufficient register for the two powered actions consists of
\begin{itemize}
\item two arms for the initial polarity comparison below,
\item at each of the two signs, the four high-report forecast
means at the base and at the positive and negative perturbations
of each axis,
\item at each sign and report, the four forced command survival
scores and the four terminal means of the proposed winner.
\end{itemize}
This gives $2+2(4\cdot5+2\cdot8)=74$ cells. Each cell has
a numerator and a denominator. The polarity arms use the
constant denominator one. The exchange has no role-change
command, so reserve the two unused command positions and fill
them with repeated legal controls. The exchange can likewise leave
both polarity results unused. The action proposed on a
high report changes the detent and, in $C$, the working tip.
On silence it retains both. If the proposed action's lower survival bound
exceeds \emph{every} executable competitor's
upper bound, the controller can exclude
them all even if they pass every margin test. Thus the four winner margins suffice for this
choice. We still read the entire terminal vector of each
forced copy. Calibration of an abort frequency, a further
score or a different decision may use more coordinates.

Take independent repetitions for each prescribed physical
experiment. A single repetition may supply many entries.
In particular the two records $J$ and $JZ$ generally depend
on each other. Let $x$ denote the original observation and $u$
all auxiliary readings from this trial. Summing its joint mass
$p(x)K(u\mid x)$ in $u$ returns $p(x)$, since the conditional
row sums to one. At a null atom any probability row suffices.
Applying this equality in every repetition shows that each
coordinate has its own product law. This argument requires the original mark to be a projection of the physical trial with the same padded debit. Substituting independent artificial marks for unobserved responses would not meet this requirement.

The following allocation preserves a single initial error allowance
$b$ when recording the extra observables. Predeclare $M_0\ge148$
scalar coordinates including the abort and timeout indicators,
all used joint scores and any additional perturbations. For an
allowance $b'$ the simultaneous radius at each attained count
$m\ge1$ is
\[
 c_m(b')=\sqrt{\frac{2}{m}\log\frac{2M_0m(m+1)}{b'}}.
\]
The two-sided bounded-variable bound for a single coordinate
is $b'/[M_0m(m+1)]$. Summing first over $m$ and then over the
coordinates proves the claim for the potential
sequences. Alternatively, apply \eqref{d:vtag:32dpp}
with the appropriate conditional means. No independence across coordinates is used.

For the decision, fix a common final count $n\ge M_0$. Use
$b'=b/2$ for the prefix guarantee and take in addition the
fixed-count radius
\begin{equation}\label{learn:lifted}
 a_n=\sqrt{\frac{2}{n}\log\frac{296 n(n+1)}{b}}.
\end{equation}
The probability that any final scalar estimate misses this
narrower interval is at most $M_0 b/[148n(n+1)]\le b/2$.
Hence both statements hold on an event of mass at least $1-b$.
Only the prefix bound allows the count to be selected after
looking at the data. A coordinate taken in a different
experiment requires its own repetitions, and a forced
continuation incompatible with an existing trial requires
another copy.

If each raw mean has error $\xi<.04$ and $\E J>.25$, the
quotient error is bounded by $2\xi/(.25-\xi)$, since
$|\E[JZ]|\le\E J$. To implement an absolute cell tolerance
$r_c>0$, round each mean down to a multiple of $1/q$. Choose
$q,n$ so that $1/q+a_n<\min(.04,r_c/20)$ and enforce any
further required precision for $c_n(b/2)$ at the same time.
The stored denominator then exceeds $.20$ and the sampling
and rounding part of the quotient error is at most $r_c/2$.
Reserve the remaining half for transfer. Reject the estimate if the denominator is
unavailable or uncertified, even at initialisation.

\paragraph{Transfer through a possibly changing input.}
Match the orientation, initial law, local augmented generators,
costs, absorbing rule and clock padding of test and service.
The resulting local error is zero by \eqref{d:vtag:7e}. Account for censored preparation and disposal by
including the probability mass of the missing events.
If an additional input change has rate $a$ over duration $D$,
couple the two experiments to their fixed-input versions up to
the first change. Each bounded joint statistic differs in mean
by at most $2(1-e^{-aD})$ in each experiment. Add both errors
before inverting the denominator or apply \eqref{d:vtag:17n}
directly to the joint laws. This includes changes after loading.
Keep both input branches in \eqref{learn:commission}.
Discarding a minority mass of order $\epsilon$ before division
by a small perturbation can invalidate the sign test. For a
fixed mixture weight the difference from a pure branch
derivative is at most twice the minority weight times a
uniform bound on both derivatives.

Pairs measured on a different input draw cannot certify
the present $V$ effect. Use paired arms at the actual physical
configuration in the current commitment frame. A switch
between the arms or before operation is also charged in
\eqref{d:vtag:48} and \eqref{d:vtag:32al}. For conditional
population prediction include the reported mixture and
increase the allowance for any invalidated cell, including
the derivative division in \eqref{d:vtag:7e}.

In the release and commitment counters expose only the binary
success marks of the detent lotteries, their validity bits and
the fixed ticks. A public precursor and paid operating receipt,
if present, precede the block. Keep forced route indicators,
exact terminal work and unquantised times out of these
counters. Measure other observables on separate units. A
missing required preparation, disposal or mark ends that
certification attempt. Use the private clocks and the finite
signed row outcomes of \eqref{d:vtag:41}, with perturbations
in a compact interior neighbourhood.

For any eligible finite history $h$ through admission, include
the preceding strobe, commands and thresholds. Both binary
route outcomes have positive probability in either fixed
orientation. In $X$ this uses the interior lottery, without
forcing either outlet. Replay the same comparison bits,
required completions and private coins. The independent stable
tests, dummy loads and private bits have the same laws for
both orientations. Their structural zeros disclose no switch.
In $C$ both repairs, service, a required productive spare
and a post-demand check all have positive probability in a
fixed orientation. In $X$ revalidation comes before terminal
demand. A silent period produces no new route record. If the individual dies early, there is no subsequent admission.

Integrate out the unobserved times. For growth use the
probability of completing the block in \eqref{d:vtag:58}
and for activation use the spare and assembly bounds of
Section~\ref{d:V:sec:composition}. The new input has the
specified fresh conditional law given the installed detent
and the operating receipt. Multiplying the positive lower
probabilities of one compatible sequence, including the
least positive prior where needed, gives $\rho_h>0$ for the
likelihood of $h$ given no extra switch. With the finite cap
put $\rho_*=\min_h\rho_h$ and $q_s=1-e^{-aD}$. Then
\[
 \PP(\text{extra switch}\mid h)
 \le \frac{q_s}{(1-q_s)\rho_*}.
\]
This uses the no-switch part of the denominator alone.
Double the bound for a signed-mean displacement. Charge it
at every retained prefix in the admission allowance of \eqref{d:vtag:32d} and in the release allowance $\bar\beta$ used to certify \eqref{d:vtag:42}. Apply \eqref{d:vtag:21c} to derivative
columns. Any further observation that is impossible without a switch
requires either refusal or a separate conditional law. The common
rate $a$ is chosen last. The pathwise allocation in
\eqref{d:vtag:48} counts every switched frame as a possible
error about the hidden mode. Survival and margin forecasts
still include switched paths, including on silence.

\paragraph{Using the fitted slopes on the same histories.}
Choose positive rational tolerances below one hundredth of
the strict sign, row, effect, endpoint and gain slacks in
\eqref{d:vtag:38}--\eqref{d:vtag:47}, allowing also for the
finite sums and products in \eqref{d:vtag:32anp} and
\eqref{d:vtag:32ao}. For the stable row use its own positive
slope after fixing $T$. To bound a central difference, take
the spacing $h_f$ rational and interior, with $M_i h_f^2/6$
below one quarter of the intended row tolerance, where $M_i$
bounds the third derivative. Such bounds follow by
differentiating the finite clock products or the killed
exponentials in \eqref{d:vtag:20}. Sum the two arm errors separately for physical transfer and measurement. Require each sum to be below $h_f$ times half the row tolerance.
Include the factor two in converting probabilities to
normalised signed readings in \eqref{d:vtag:21c}. Physical
preparation, censoring and switching errors have to meet their
bounds separately. More trials reduce the statistical term.
They cannot reverse a constructor failure, and
$\mu_0$ remains fixed as the sample size increases.

The measured weights determine whether the two powered settings pass the test. Write $I_k$ for the current
margin, $X_k$ for the stored baseline and $L_k=X_k-r_c$.
On the high line, survival with the setting unchanged is below $.75$, so
$u=1-\max(0,\widehat S_0-r_c)\in[.25,1]$ on coverage.
Normalise $[I_k-L_k]_+$ to total $u$, with zero weights
if their sum vanishes. The slope of the stored loss is
the negative weighted sum of the four central differences.
All these operations and sign tests can use rational
arithmetic. Each baseline satisfies $0\le F_k-L_k\le2r_c$.

For $C$ choose $W=1000K+998$ and debit $K+1$ per repair,
so the normalised debit is exactly $.001$. Disable rapid
fill on the short forecast and take $h_f=\Delta=1/v^2$ for
a large integer $v$. The leading horizontal coefficient
in \eqref{d:vtag:43} divided by $A$ exceeds $.0001$,
since $a_w>2$, $a_c\le4.002$ and $a_d<2$.
The strict estimates there are uniform on the covered
widths $2r_c\le\Delta^2$. Thus the smaller magnitude
exceeds $G_C=.0001\Delta/4$. The uniform bound on the third derivative
ensures $M_i\Delta^2/6\le G_C/20$ for
sufficiently large $v$, chosen before $K$. In $X$, $R>.998$ and
$R'/R>\epsilon/128$. The smaller magnitude in
\eqref{d:vtag:44} exceeds $G_X=.049(\epsilon/128)/4$,
using $u\ge.25$ and $p_*\ge.995$. The two smooth rate
curves for each sign have fixed parameters after $T$ is
chosen. Take $h_f$ small enough to limit central difference errors to
$G_X/40$ on each such curve. Multiplication by a live gap
of at most two and convex mixing give $G_X/20$ per row.

For each device let $G$ denote its bound. Impose also
$r_c<10^{-5}$ and $r_c\le h_fG/40$. In either device,
measurement and transfer contribute at most $r_c/h_f$ to a
central difference. The weights sum to at most one, so each
gradient coordinate has error at most $3G/40$. This proves
\eqref{d:vtag:45} from the measured numbers. In particular
the zero-weight convention cannot occur on a covered high
line. Separately, a true survival gap above $.00022$ loses
at most $4r_c$ when comparing outward intervals of two
actions. This includes the automatic fallback upon a failed
pulse. For the four winner margins the respective bounds
$1.85(.80)-1$ and $1.1(.943)-1$ remain positive after a
loss of $2r_c$. These tests precede activation. The physical
endpoint never has to be extrapolated from the local slope.

For a recomputed gradient reserve a further $G/100$. If the
absolute column error is $D_J$, the old absolute entries are
at most $M_J$, the urgency error is $e_u$ and the summed
shortfall error is $e_q$, require
\[
 D_J+M_J(e_u+2e_q/Q)\le G/100
\]
with $Q>0$ the new shortfall sum. Subtract the two normalised
shortfall vectors and bound the numerator difference and
the sum difference separately to obtain $2e_q/Q$. The
new magnitude then exceeds $.99G$, and the fitted error
is at most $(3/40+1/100)G$, less than one tenth of the new
magnitude. The same calculation applies to a switched
response with the stated transfer control.

Even a rare error can have a large derivative. For example, with corruption probability $p>0$, replace a zero
mark by $\sin(dx/p)$ on the corrupted branch. The mean is
uniformly within $p$ of zero and its derivative at zero is
the arbitrary number $d$. For the present finite generators
$Q(a,x)$, continuity of $Q$ and $\partial_x Q$ at $a=0$
gives continuity of the derivative of the exponential. In
the differentiated integral on the unit interval the norm
of the integrand is bounded by
$t\exp(t\sup\|Q\|)\sup\|\partial_x Q\|$ on a compact
neighbourhood. Products and mixtures with fixed
post-report weights preserve this convergence. The positive
lower bounds on conditioning masses allow division. After
choosing the finite probes and capacities, one small positive
rate therefore suffices for all of the indicated comparisons.
This conclusion for post-report copies requires the specified
response laws or a measured transfer to them. Agreement only
on the probability of a verified return would leave these
derivatives undetermined.

\paragraph{Cost and probability of initialisation.}
Take $b$ small enough that the calibration allowance $b$
and the five stable test shares together with the other
initial tests fit the allocation above. In particular use
$b\le\epsilon/32$. In addition to $74n$ basic trials and
$5k$ stable trials with count $k$, budget $e$ further frames
for all distinct physical exposures just specified, including
every exposure tried in the clock scan and the additional
diagnostic below. Count once an installation
write, $l$ applicant frames and one full service frame. Even
an early acceptance leaves the remaining reserved frames
charged. Include all reads, reset, disposal, failed writes,
exports and temporary storage in the cost calculations below. With fixed
trial counts and fixed rational settings the initial word
widths are $O(1+\log(W+1))$. An integer mark of magnitude
at most $m$ has partial sums in $[-nm,nm]$, hence an offset
counter with $\lceil\log_2(2nm+1)\rceil$ bits suffices.
Unreduced rational products add operand widths and addition
uses two cross products. Long division takes a quadratic
number of bit operations in the working width. Thus the
actual padded per-frame ceiling $D_f$ can be chosen polynomial
in $1+\log(W+1)$, with coefficients fixed before $K$.
There are
\begin{equation}\label{learn:funding}
 f=1+74n+5k+l+e+1
\end{equation}
frames. Choose $K$ large enough that $fD_f<\sqrt K$. This
bounds every preceding control debit and leaves the stated
repair and maintenance guards. The serial trials use their
own paid stores. The added $e$ frames buy no further retries.

Let $T_0>0$ be the entire paid startup duration including
the extra frames. Choose a startup exponent $0<d\le .0005$.
For the numerical installation below take $d=.0005$.
Increase the speed of the independent auxiliary preparations
until their joint completion probability $q_0$ exceeds $e^{-d}$.
This is possible because the product of the
finitely many factors $1-e^{-rt_j}$ for disjoint
slots of positive lengths $t_j$ tends to one. The outcome laws still include deaths during tests.
Choose the independent old-duty hazard
$\lambda_A=(d+\log q_0)/T_0>0$. Then
$q_0e^{-\lambda_A T_0}=e^{-d}$. Let $h\ge1-b$ denote the common
table coverage mass, $c_0$ the separate stable credit and
$\nu(x)$ the applicant mass at measured record $x$ for the
correctly installed sign. On the joint coverage event,
the orientation comparison below installs that sign and all observable
denominator, direction and endpoint tests pass at both
detents. Hence the credited row is
\[
 \nu_A(x)=\nu(x)c_0 e^{-d}h .
\]
In the numerical installation the startup factor is $e^{-.0005}$.
Throughout this family the additional loss beyond the stable credit
sums to at most $1-e^{-d}(1-b)\le1-e^{-.0005}(1-b)<.001$.
The same identity follows by
summing first over the actual table histories. On each
covered history the issued command at every strobe is the
one specified by its report. With the same subsequent
clocks the result agrees even on interrupted paths.
Induction over a finite sequence therefore gives the same
continuation whenever the installed sign and the retained
reference determine the subsequent law. Thus $h$ enters the
bound only once. If additional stored fields affect the response,
retain them in the transition state or certify uniform
transfer over their possible values.

For each credited reversal the stable slope is the measured
positive one from startup. The new route uses its own paid
measurements. The displacement of the base in the second coordinate is $-2s$ by \eqref{d:vtag:47}, leaving the first coordinate and its
protected physical dependence fixed. The restored protected
output remains in its prescribed range and the new detent
again has magnitude one. Thus the same residual and trust
bounds apply at the next credited reversal. The fraction
above $.99$ concerns the fitted same-state loss on these
updates. It gives no probability of a successful physical
actuation. That probability enters the separate endpoint
and first-return laws.

\paragraph{Scoring a complete program and its return.}
For a predeclared finite set of forced leaf commands, record
the product of the indicator of actually reaching each paid
prefix and the terminal mark under the corresponding forced
command. Sum these joint means over the disjoint leaves of
the chosen program by \eqref{d:vtag:32s}, including stopped
leaves with their actual marks. Use the actual protected
implementation and require simultaneous coverage before
selecting a rule. Charge the separately measured endpoint
overhead in \eqref{d:vtag:24}.

For a return with renewal, include the demanded slot, revalidation,
material checks and refill. In the $V$ fixture let $d_+,d_->0$
be lower bounds on the magnitudes of the signed effects obtained from
the independently specified rate bands. At calibration only,
latch the command and run a separate fixed block on the held
input of the private copy. With $d_0=\min(d_+,d_-)$ and
absolute recording error $r_0<d_0$, the sign error for $N$
independent signed trials in $[-1,1]$ is bounded by
$2\exp[-N(d_0-r_0)^2/2]$. Use the actual paired and frozen
tests for any required revalidation and the installed snapshot
on a stay. This operation uses no overall program score.
Unless diagnosis fails, the input switches again or
validation is interrupted, the observed renewal tag $J_{\rm tag}$
agrees with the true matched tag. The symmetric difference
is contained in that union, so the three masses bound the
discrepancy of their probabilities. Count every missing
result as uncertain. For a conditional tag intersect these
events with the prefix before dividing by its positive
mass. Choose the block length, speed and extra exposure
allowances accordingly. Charge all its time and expenditure
to the private calibration. Only the aggregate tags and
margins used in decisions need estimation.

Equivalently, if the sole test slot is required
for the endpoint copy, latch its observed outputs
and dispose of that copy before running the new
paired tests. The spare, end service and renewal
are local to the copy. Private record computations
consume the reserved scratch and run on separately
prepared serial test units with that recorded
detent in the same frame. They do not require
nested test slots. For a schedule requiring
concurrent exposure, the target-side hazard over
the omitted intervals must be preserved.

In $X$
generate the two independent prefix survival
indicators by the same clock on a separate timed
shell before disposal. The product has exactly
the required exponential survival. In $C$ use
the same independently clocked holding hazard
with phase-specific rates. Charge any difference
in the chance of preparation loss or input change
as in the ratio bound. This serialisation is
valid because the target does not act on the
other tests until the latched decision and all
relevant pre-demand clocks are independent
conditional on the fixed physical input.

Freeze a library only after all denominators, both
leaf enclosures, every required terminal guard,
the full update arithmetic and its complements on
both detents have passed the paid pre-evaluation
test. A forced arm can run before any score, estimate of program value or terminal policy is available. Data for later selection are covered
simultaneously. A frozen decision uses the
certificate attached to its own input cell, with
all costs already included. At each use, the controller repeats the
finite checks and validates the guards. If a table
fails the preliminary tests it never enters the
library. The calibration thus needs no previously successful policy.

\noindent\textit{Installing the initial orientation.} 
In $C$ the sign convention assumes the first detent
agrees with the formed incumbent. No bath colour or
correct detent is given to the learner. Before
creating any record, use the same raw convention
for every occupied constitutive port. On fresh
private frames measure the joint success of that
incumbent type and each detent, paying for the
two compulsory repairs. With fixed orientation
and no other loss the difference between the
better and worse means, under the fair prior, is
\[
 \tfrac12 C_R R_{50}
 [V(k_H)-V(k_L)](R_5-R_3)>.040 .
\]
This follows by interchanging the two repair
probabilities on the opposite draw. All other
measured transfer and completion losses can be
kept below $.002$ per arm. Use the same paid
bounded-mark estimates to choose the larger
joint survival with error widths below $.005$,
charging the frame count and its share of
initialisation error. This learns the polarity
even with a reversed wire convention. With no
occupied constitutive port there is no such
association to learn, and the two detents in $X$ tie in mean survival under a fair input at equal exposure. Their work margins may differ. Start with the
installed one. Any initial setting operation
uses the charged unprotected commissioning
write before freezing the addresses. After
commissioning only a certified AFM transaction
may change that setting. The initial sign can
be arbitrary relative to the \emph{next} hidden
input.

The first $P,V$ admissions require an
actual commissioning frame with the
fitted installation, the same paired
tests and fresh validation. No pre-approved
records are present initially. For any installed detent independent of the fresh fair frame, the chance of a match is $1/2$.
Use independent frames and the same detent code
after a failed initial fit. Pay to clear only the scratch
space used by the failed attempt. On a matched frame, the joint probability
of commissioning failure can be kept below $.01$
by the preceding counts. Over $l$ frames the
probability of no matched success is at most
$(1-.49)^l$ apart from the allocated errors,
by conditional multiplication. Once committed, the
stable row is retained. A fresh input
can reverse immediately after commitment. No
successful diagnosis of this new draw has been
assumed. If an initial attempt fails, the
incumbent remains on its original duty until the
predeclared deadline. No operating program is
certified from the failed table.

To see the selection step, expose independent potential frames with all arms, validation and terminal flags before reading any acceptance. The initial stable measurements concern a disjoint set of clocks. Conditional on their success and the earlier refusal events, the next potential frame still has its original product law. In particular, retain the smaller event of an approved matched fit together with successful tests and receipts at that index. Any earlier false approval is an error, never a new independent attempt. With stable credit at least $.998$, $.51^l<.001$ and the remaining loss budget below $.001$, the resulting launch mass exceeds $.995$, since $.998(1-.001)-.001>.995$. Here the loss budget includes the probability of premature acceptance and loss of old duty. The argument conditions on the frame index only through previous trials. The selected data need not be an unbiased training sample.

\noindent\textit{Work and memory requirements.} 
Each supervised block has a fixed array of slots.
Include read, compare, branch, trace, guard, context,
fit, evaluation, endpoint, activation, isolation,
latch, abort, erase and padding instructions in
\eqref{d:vtag:2b} and their paid durations in the slot times.
For every slot $i$ let $L_i$ be the maximum number
of bit operations of its specified finite rational
circuit over its finite data words. Charge
$L_i b_{\rm bit}$ using actual and balancing dummy
loads, and at most
$\sum_j b_j N_{ij}^{\max}$ for its capped reaction
channels, with each charged event counted only once.

Reserve memory for both full commit blocks,
the candidate and the rollback copy, the cached
four rows and three two-vector nodes, all signature,
trace and evidence arrays, the table of joint counts,
one descriptor per evaluated program, the two
outcome latches per comparison, the actual slot
clocks and a disjoint scratch array of size
$\sum_i L_i$ bits per circuit invocation (reused
only after paid clearing). Bound the number of
counter words by the number of registered cells
times the number of counters per cell. Each word
needs $\lceil\log_2(2+2m_{\max})\rceil$ bits for
a signed sum of at most $m_{\max}$ marks, with
extra bits for the fixed rational scale. Include
a fixed bound for each rational product by summing
the operand word lengths through its finite circuit.
This finite allocation is independent of the number of past cycles.

Writing $b^{\rm pad}$ for the work spent at extra contacts
dissipating unused reservations, the combined
identity on every prefix, before or after an
unsuccessful operation, is
\begin{equation}\label{d:vtag:49}
\begin{split}
 w_{\rm all}+E_w={}&w_{\rm all}(0)+I_w-
 \sum_{o,a}b_oN_{o,a}-\sum_{j,a}b_j N_{j,a}\\
 &-b^{\rm pad}-r\sum_a(N_{T,a}+N_{H,a}+N_{L,a}),\\
 m_a={}&m_a(0)+\sum_o \Delta m_{o,a}N_{o,a},\\
 M_{\rm all}+E_M={}&M_{\rm all}(0)+I_M .
\end{split}
\end{equation}
Here $a$ runs over the installed system and each
occupied test unit. The second sum omits the separately
displayed exchange counters and all already charged
instructions. Disposals transfer the remaining store
and the actual occupied packets, including partially
prepared shells, to exports. Count clearing or exporting a register occupied by $m$ units as a disposal operation with memory increment $-m$. The last identity holds
by species with reaction conversion entries, or as
written for total conserved constituents, including
the replaced active packet. It follows event by event
from \eqref{d:vtag:2a}--\eqref{d:vtag:2c},\eqref{d:vtag:21e}--\eqref{d:vtag:21h},\eqref{d:vtag:37f}.
A monitor wired to the physical store incurs its
activation and memory cost once plus each actual
charged write. The counts in \eqref{d:vtag:49} refer to physical
events even if they have no foreground observation.
A failed measurement therefore incurs its actual
cost, and a retry requires further payment.

Once the counts, tolerances and exposure slots are set, fixed-width arithmetic suffices for the rounded margins and empirical frequencies. Store normalised
work to a fixed outward tolerance, retaining exact
integer guards. Identify the work port by its exact
packet difference at full register precision. The
number of program words is fixed. With word width
$L_W=1+\lceil\log_2(W+2)\rceil$ a finite sequence of
additions, comparisons and schoolbook products and
divisions costs at most $K_0(1+L_W)^j$ for some
fixed $K_0,j$ obtained by summing circuit lengths.
Use the paid scalar joint estimates above. Enumerating
all $W$ states or all possible work-indexed policies
is unnecessary. Raw program symbols are the fixed
finite quantised codes of \eqref{d:vtag:32dp}, before introducing
work-counter widths.

All commands are enumerated
on those symbols. Higher precision for the work
guard does not enlarge the raw program alphabet.
Fills of $W$ packets are physical fuel inputs at a
capped store. Each carries its own energy, with a
fixed paid fill gate and full latch. Where individual
input counters must write $W$ times, power them by
a declared extra packet on each such input, dissipated
on the same transition. Those paired imports and
costs cancel in \eqref{d:vtag:49}, with exactly one net packet
per admitted jump as in \eqref{d:vtag:1}. The final ordinary
monitor needs only a bounded refill count after
a paid cap reading. No unlimited foreground work
is drawn from a bounded focal store.

Choose $K$ larger than the total nonmaintenance
foreground costs of one exchange period, including
the worst-case test preparations and the readmission
schedule. The local test stores pay their own
maintenance and their work is separately imported
as in \eqref{d:vtag:37f}. Take $B=2K+2$, $r=B+1$, $W_X=10K+14$.
Require also enough for the finite initial training
and commissioning controller expenditure. Choose
$W_C+2$ a multiple of $1000$ so large that these
controller costs and all target costs excluding the
two scaled repairs use less than $.04W_C$ between
mandatory fills. Internal repairs in calibration
copies debit those copies. Both choices exist since
$(1+\log W)^j/W\to0$. Use the larger bit width, slot count and memory
allocation in both interfaces.

Local durations
are measured by the ordinary physical clock ports.
The list of operations and deadlines in slot units
is shared. Slot lengths can differ across interfaces.
The additional material and work in all local copies
are counted imports, bounded by the fixed trial
count times their per-copy caps and preparation
sums. Every admitted block finishes on time if each
instruction has positive duration less than the
slot length divided by twice the circuit length.
The required high fill rates are positive and finite by the jump-group bound. This establishes the order of choice without treating larger counters as free.

The timing of each work reading matters because inserting a refill can change a decision in Lemma~\ref{d:rV5}. In $C$ even the two repair debits and all remaining foreground charges between fills fit within
\[
  2(W_C+2)/1000+.04W_C<W_C .
\]
Use the prescribed paid reading and monitored refill before the strobe, with the cap latched through the common tick and the fallback reserved even on timeout. A completed refill establishes the cap at the scheduled observation. It leaves the later charged program intact. At closure prepay the final monitor and resets in the controller account of \eqref{d:vtag:49}. Complete the actual fill after the last remaining debit. For a fill of at most $m\ge1$ packets in time $t$, assign $t/m$ to each successive input. If the admitted rate while below cap is at least $\lambda$, the probability of a missed fill with no other interruption is at most $m e^{-\lambda t/m}$ by the union bound. Charge interruptions separately. Apply this bound in the designated fast phases only, with their own counters, within the allocated losses. The slow forecast retains its original rates.

In $X$ there is no intervening top-up. Write $c'\le K$ for the total nonmaintenance prefix debit paid by the high member. On the matched routes of \eqref{d:vtag:37}, transfer in mode zero and retention in mode one leave respective high stocks $B-c'$ and $r+B-c'$ after maintenance. The low member has paid its $r$ in either case. Since $B>K$, every preceding debit fits as well. Include the endpoint monitor, reset and release in the prepaid prefix. On closure read the endpoint, clear the latches and export the residual. The next input must actually arrive before expenditure resumes. Each test copy uses its own paid supply. These schedules preserve the observations used by the selector and keep timeouts in the attempted law.

In the initial acquisition grace take a finite
number of frames sufficient for all joint counts,
commissioning and the declared concentration levels.
During this interval, the focal source uses its existing
apparatus to perform the original indispensable task.
For example, charge one maintenance load
per frame from a counted initial preparatory
reserve, before any new challenge allocation.
In $X$ export all of this reserve before the
first ordinary \eqref{d:vtag:37} input. It never subsidises
a new route. Initial observation and capsule
materials are paid even if commissioning fails.
In $C$ refill to the ready guard as above.

For any prescribed $z_A>0$ choose a member of the startup
family anew. Allocate a positive share $z_0<z_A$ to the
auxiliary preparations and old-duty exposure. Choose
$0<d\le .0005$ so that $1-e^{-d}<z_0$, then choose the
preparation speed and $\lambda_A$ as above. Fit any remaining
unintended acquisition losses within $z_A-z_0$. These choices
are made before operation. The fixed numerical installation
retains its stated loss. This phase has no pending
\eqref{d:vtag:37} load. Per-exposure test-member hazards
retain their challenge laws. With a fixed independent old-duty
hazard $d_A$, instead multiply the bound for acquisition without
that hazard by $e^{-d_A D_A}$ for its finite duration $D_A$.
The acquisition probability is at least
$1-z_A-(1-.49)^l-\eta/4$ under the former choice.
For the product comparisons below, choose the actual
statistical suballocations smaller if necessary.
This accounts for initialisation on the same lineage and counts the probability of the validation sample only once.

Finally choose the within-cycle change rate $a$
so that $1-e^{-aD}$ fits \eqref{d:vtag:48}, the transfer
allowances divided by $2h_f$, and the numerator
accuracy just derived, with all calibration frame
durations included. For a finite generator the bounds also follow from
\eqref{d:vtag:32ab}--\eqref{d:vtag:32anp} on a compact parameter range.
There are only finitely many upper bounds on the rate, all strictly positive. Its law may be unknown within this interval. No initial frequency table requires the hidden mode as an input. The registered independent input law and
the extra switch clock together have stationary
marked-response laws for every installed detent.
Both calibrated response rows can therefore
be reused across visits. The latent state
changes within a stationary joint kernel. Thus
$T_{\rm exp}=\infty$ is justified for the
joint-response table.

If the kernel itself can change, a monitor for such changes uses \eqref{d:vtag:17a}--\eqref{d:vtag:17g} and its own
charged allocation. A change of latent
state within the law updates \eqref{d:vtag:17n} at every new
physical observation and never revives a stale
table. All tolerances above are strict. Small changes
of the positive finite rates, hazard integrals,
times and per-word energy scales preserve them
at the same integer capacities and controller
limits.
\end{proof}

\Needspace{12\baselineskip}

\subsubsection{Recovery under a rule chosen before diagnosis}
\label{d:V:sec:joint-return}

The controller must choose how to diagnose the system before it sees the report. Including the time and work of that choice lets us give an unconditional recovery bound from each covered initial state.

For this comparison the direct option fixes the serving tip in $C$ or the routing instruction in $X$ independently of the fresh draw. In particular no responsive spare socket is exposed on that option. We consider the alternative with an exposed socket separately in the proof.

\begin{thm}[Recovery from the old setting in both systems]\label{loc:physics-machines-2715}\label{d:rV79}
\label{d:V:thm:joint-return}
For either physical interface, there is a funded class of ready states with both a
stable record and a current route record. From
either orientation at the fresh fair draw, the same
finite library and selector \eqref{d:vtag:32s}--\eqref{d:vtag:32t} choose
the paid comparison program. After accounting for evaluation,
the unconditional probability of survival to $H$ and
the probability of survival
with a funded matching return exceed $.79$ in $C$ and $.91$ in $X$.
These lower bounds hold also starting at the actual
reversal, before any report. The joint return after
an actual reversal includes AFM correction, selective
record replacement, and, wherever a spare carries
the indispensable role, assessed physical promotion
and successor renewal. Each bound is strict on a
common region of finite parameters. The two domains remain
as specified in \eqref{d:vtag:1} and \eqref{d:vtag:37}.
\end{thm}
\begin{proof}\label{loc:physics-machines-2734}
Register both the option of running no
additional program and the comparison tree, with the same leaf enumeration of available
controls, the no-op and the certified protected update.
An unannounced fair draw provides no free precommitment
cue. At the direct state both records are active, so
no compatible direction remains. In $C$ even a freely
supplied single choice between the two constitutions
has success at most $(1+.001)/2$ on the stationary
draw, before losses, since that choice is independent
of the draw. In $X$ every such routing mixture has
success at most $1/2$. This includes the choice to
wait with no precommitment information, since nothing
observable before commitment distinguishes the two
inputs. Give the comparator all saved diagnostic work
and latency. The extra switch probability still puts
each upper bound below $.51$. The comparator has no access to the diagnostic test whose value we are measuring. The equal-information comparison for a
learned predictor is made separately below.

The relevant independence is that of the \emph{actual serving identity}. To see why the command alone is insufficient, expose the paid responsive socket in $C$, always request a pulse and leave the old detent fixed. A miss can preserve the incumbent. If the setting is unchanged, retain the optimal terminal race except in the event of an incident or a filled socket of probability at most $.00045$. On reversal retain the lower-detent race when the opposite part takes over, dropping the incident set. More precisely, couple the lower race to the matched one by an extra independent success filter with probability $R_3/R_5>.898$. In the calibrated regime the matched race exceeds $.814$, and we may take incident mass at most $10^{-4}$ in each branch. Under the fair prior, the resulting probability of clean service is at least
\[
 [ .814-.00045-10^{-4}+.814(.898)-10^{-4} ]/2>.77 .
\]
Although the controller receives no report, the seating mechanism still responds to the hidden input. The fixed-actuator comparison below includes this policy.

The prefix evaluation $E$ pays to check the stored
joint response intervals, including the two report
masses, the direct option and all tagged returns.
It uses neither a physical probe nor
a readout of the hidden orientation. A fixed bound on the arithmetic count,
at least one emergency reserve and constant live
timing ensure it ends exactly on schedule whenever
the focal constructor survives. The independent
survival factor exceeds $.999$ and is included in
\eqref{d:vtag:40}. Thus uncertainty about the time needed for
arithmetic introduces no additional live
failure branch in the operating class. If initialisation fails, the table is invalid or
the budget is insufficient, the controller
cannot select this tree. It pays the actual prefix
cost and uses the specified direct fallback. These cases lie outside the certified class.

The report in \eqref{d:vtag:42} is the only precommitment observation
besides the fixed live clock, prior records and
funded receipts. On $Y=1$ the alternatives in $C$ are to retain the incumbent unchanged,
replace it only, retune the actuator only or both replace and retune.
The strict gaps in Theorem~\ref{d:V:thm:step} select
both. In $X$ the learned detent is the available
focal change. On $Y=0$ no release is authorised,
the projected step is zero and the fallback is to
retain the current setting. In $C$ a paid attempt at replacement
with the old detent has smaller total survival
even when an empty socket preserves the incumbent,
by the low-report comparison above.
Theorem~\ref{d:V:thm:step} checks \eqref{d:vtag:32f} for each
change and \eqref{d:vtag:32t} also for the unchanged leaf.
The fixed intervention wiring supplies no other
foreground detent write. The challenge itself
can fail on either line. The sensor uses a saturating
comparison and a one-sided threshold. It reports zero
on an incomplete test if the system survives to
the reporting time. The leaf check distinguishes a failed test from physical death.

After an actual reversal, count only paths with a correct
live report. Subtract the entire switch, incomplete
preparation and postcommit error allowances even if
a correct decision happened accidentally. From the
fixed physical orientation the matched repair and
catalytic success exceed $.815(.999)$ in $C$ and
the matched routing survival exceeds $.95(.998)$
in $X$ before the small additional hazards.
Require aggregate additional loss less than $.02$
per operating attempt, including the probability
of failure to dispose, to fit and validate a replacement,
to restore apparatus and to complete the ready refill.
This follows by the finite jump-group estimate,
the fitted effect gaps, \eqref{d:vtag:40},\eqref{d:vtag:48}, and the chosen
positive auxiliary hazards.

More explicitly, keep the loss
in each of the five groups (disposal, fitting, validation, apparatus restoration and refill) below $.002$, both
postcommit survival losses together below $.005$
and the remaining report and switching losses below
$.001$. There is no requirement that an old
apparatus recover after actual death. The same
bounds on a stay use the old operational detent,
trial close and maintenance. Thus both claimed
lower bounds hold on the pre-report physical
law with slack, conditional on either draw.
The measured complete-program intervals of
width below $.004$ certify \eqref{d:vtag:32t} and the
pre-evaluation comparison \eqref{d:vtag:32tp} over $.51$.
Initialisation loss can for example be chosen
below $.005$ without exhausting those gaps.
The action correction also beats the otherwise
identical promoted but unretuned branch in $C$.

A second comparison grants the \emph{identical} paid
report, timing, work, histories, spare, and all
material decisions but holds the persistent actuator
fixed. We allow the best material choice for each true
input, lossless preparation and free renewal.
In $C$ the two repairs remain mandatory. At reversal
this bounds both survival and ready return by $.737$
plus the extra switch allowance. On the fair mixture
the bound is $(.819+.737)/2+.001=.779$.
In $X$ the corresponding bounds are $.051$ and $.501$,
because the installed routing lottery is fixed.
Every randomised policy based on the
observed history in this comparison class satisfies those branchwise upper bounds.
The full program attains at least
$.815(.999)-.02>.794$ and $.95(.998)-.02>.928$.
Thus even with the same information there is a
strict survival and funded-return advantage. The
calibrated gap remains positive after two $.004$
outward allowances. An unrestricted controller capable of the same writes can match this performance.
The strongest observation-free comparison
is made under the original hidden prior. An
observer told there was a reversal would have
different information.

To specify the return time precisely, include the
physical clocks through cleanup in $D\ge H$.
In $C$ each successful return leaves the new or retained
mechanism operative, an empty spare slot and
quenched test substrate, empty test shell,
closed trial counters, renewed latches and
available apparatus. A counted influx replenishes
the work store, and the next impact sets
the two operative stocks to one at observable
challenge entry. In $X$ both maintenance debits
have been paid. Residual stores are exported on
the actual decay transition. Include the two
empty, cleaned slots, unused monitor and
re-armed clocks. The next passive load is the
input transition from zero, separately counted
in \eqref{d:vtag:49} before any debit. If it is timed, charge
its wait and timeout. We place the boundary of the ready state just before the fresh draw. Equivalently place it
just after loading with the new hidden input as
an extra coordinate and condition on either
load as above. Prediction at the latter boundary
uses the common observable total.

In both cases include the actual two protected
segments and their validation evidence, the
bounded persistent trace words, fixed covered
tables, paid zeroed current node and free rollback
space. Admit the entire bounded set of these
states satisfying the certified row ranges.
The reported lower bounds are uniform there.
Changing the frozen context law never edits an
old segment. The state may also retain old
unrounded reference traces for a mathematical
lift, since the decision does not depend on
rounding them. Every unsuccessful branch lands
in its actual physical state with its spent work,
prefix masks and occupancy. The attempted program
either closes its scratch and applies \eqref{d:vtag:32s} again
after the guards, or stays in the obstruction
state with the direct control and ordinary
physical clocks. An obstruction is excluded from
the tagged kernel even if alive. No paid recovery
has been inferred from that exclusion.

Use the first-return construction of \eqref{d:vtag:32y} conditional on draw $b$ relative to the installed setting. Write $K_b$ for the resulting instrument kernel including monitored preparation, the two reported leaves and actual post-decision return. Apply the required marks at the first return. The event here allows retention on a stay. A matched reversal requires correction and fresh admission, with assessed material transfer and successor renewal where a spare assumes the role. Put $K=(K_0+K_1)/2$ on the fresh-draw boundary.

Let $\mathcal E$ denote the covered states just described. Restrict $K_b$ further to the matched paths used in the loss estimate, giving a kernel $M_b$. If the setting is unchanged, these paths retain both segments. On a reversal they complete the turnover and fresh validation. Both paths include disposal, release of scratch, restoration of the clocks and the physical work operations specified above. Hence for $x\in\mathcal E$,
\[
 K_b(x,\mathcal E)\ge M_b(x,\mathcal E)\ge l_i,
 \qquad l_C=.79,\quad l_X=.91 .
\]
Conditioning at these endpoints and retaining only mass in $\mathcal E$ at each step proves the same product lower bound for either kernel. Thus, starting with distribution $\nu$ on the covered states, for any fixed sequence $b_1,\ldots,b_m$ of draws,
\begin{equation}\label{d:vtag:50}
\Pr(\text{all $m$ required returns}\mid b_1,\dots,b_m)
 =\nu K_{b_1}\cdots K_{b_m}\mathbf1\ge l_i^m .
\end{equation}
The product on the right uses the full tagged kernels. To obtain the lower bound, multiply by $\one_{\mathcal E}$ after every factor. A later tagged visit cannot repair an untagged first ready hit. For example, an untagged hit at time one followed by a tagged hit at time two has zero first-hit score even for $D\ge2$.
Here one can pre-sample the relative fair coins
independently, even on paths never reaching the
next challenge. The unconditional expression is
$\nu K^m\mathbf1$ and the all-reversals tagged
mass is at least $(l_i/2)^m$. The old direct
action has no tagged corrective turnover on
a reversal. Coupling to the no-extra-jump paths
subtracts at most $1-e^{-aD}$ per attempt as
already budgeted. For actual extra switches,
insert a fixed initial wait before the first
exposure. For a wait of duration $t_f$, the probability of one unannounced change during the wait and none during the rest of $[0,D]$ is $a t_f e^{-aD}$. In $C$ it can precede staging and in
$X$ it can precede a fresh load. With the same independent experiments
thereafter, recovery has positive
probability along a funded path, as in \eqref{d:vtag:32ae}.
A post-load change in $X$ affects the next
load. Elapsed time alone establishes neither a new load nor a successful response.
\end{proof}

\section{Formation, access and the proof of recovery}\label{d:block:11}
A graph may contain all the reactions needed for recovery even when the reactions cannot complete before the next deadline. We separate these questions in a random ensemble and then trace one admissible sequence of contacts and transfers. This construction establishes material access under the stated local rules. Section~\ref{d:I:sec:question} treats the separate question of assembling the control mechanism.

\subsection{An untargeted reaction ensemble with separated thresholds}

This conditional calculation isolates the effect
of support within a fixed catalogue. Section~\ref{d:V:sec:elementary}
derives the functions themselves. The sampling rule treats the catalyst identities symmetrically. It uses no information about the future environment, which type will prove beneficial or whether a reaction will succeed. We exhibit a family with explicit volume and work requirements. Its existence alone cannot establish that the same mechanism governs other chemistries or the origin of biological life.

\begin{definition}[Bounded-locality driven chemistry]\label{loc:physics-machines-2952}\label{d:def:chemistry}
For each diversity $N$, let $G_N$ be a fixed compatibility
graph on $N$ possible catalyst types. Its degree is at most
$d_*$ and it contains at least $a_*N$ vertex-disjoint edges,
where $d_*,a_*>0$ do not depend on $N$. A copying error can produce a neighbouring
type through a chemically accessible reaction. For each
vertex $i$, sample two independent generic reaction-support
marks. Write $\mathsf f$ for feedstock, $\mathsf w$
for a work packet, $\mathsf p$ for an assay pocket,
and $\mathsf o(i)$ for a site occupied by type $i$. The marks specify whether copying ($S_i$) and pocket assembly ($A_i$) are available, with reactions
\[
\begin{aligned}
S_i &: i+\mathsf f+\mathsf w\longrightarrow 2i,\\
A_i &: 2i+\mathsf f+\mathsf w
\longrightarrow 2i+\mathsf p .
\end{aligned}
\]
For each oriented compatibility edge $i\to j$, sample two
more independent marks, for staging $j$ in a pocket ($C_{ij}$) and replacing the occupant ($F_{ij}$). Their support is represented by
\[
\begin{aligned}
C_{ij}&: i+\mathsf p+\mathsf f+\mathsf w
\longrightarrow i+\mathsf p(j),\\
F_{ij}&: L_j+\mathsf o(i)
\longrightarrow \mathsf o(j).
\end{aligned}
\]
These are support labels for a prescribed catalogue.
For stock accounting, $\mathsf o(i)$ carries the
active $i$, and $F_{ij}$ also consumes the occupied
pocket $\mathsf p(j)$, one work packet and the
ligand. It puts the actual staged $j$ in the
active site and exports the old occupant, pocket
and spent ligand. Each charged assay imports one
substrate. Each required repeat consumes new
feedstock and work, with guarded refill and disposal
at the same positive rate bounds. These deterministic
stoichiometric entries introduce no extra sampled
support marks. Here $L_j$ is a local ligand produced by a staged $j$
at its actual catalytic rate $k_{j,e}$ on a paid assay
substrate. Waste at rate $b_e>0$ produces no ligand.

The same $k_{j,e}$ governs indispensable operation
after occupation. Thus $F_{ij}$ is a generic local ligand-binding
reaction. It has no information about the future success
of $j$ and can promote a candidate with a low rate. Each support mark is present independently
with probability $p_N$, or, in the heterogeneous
family, with probability in $[a p_N,b p_N]$ for fixed
$0<a\le b<\infty$ and all sufficiently large $N$
with $bp_N\le1$.

Independently of these marks and of the profiles
at other vertices, each type receives an
environmental catalytic profile with
$k_H>k_L\ge r_*>0$ and positive waste rate.
On any disjoint edge, the probability that its two
endpoints have opposite high- and low-rate
profiles across two regimes is at least $s_*>0$.
Given a present channel, its rate
lies in $[r_*,r^*]$ with $r_*>0$, and its work debit
is at most $c^*<\infty$. With positive probability, the independent
external regime process begins
a switch from regime 0 to 1 after a
grace period and later switches back. The incumbent
can support the old requirement during each finite
grace period. A local pocket holds a bounded number
of molecules and one occupied constitutive site.
The total enabled local jump rate is at most
$R^*<\infty$, independent of $N$. A promotion
consumes the old site occupant, retains the
compartment, and debits work.

Initially there are $N$ nonfissioning droplets,
each with a fixed finite work capacity and passive
feedstock. During a fixed seed interval each droplet receives a single
uncatalysed seed with probability $q_s>0$. Given a seed, its type
is uniform on $\{1,\ldots,N\}$. This specifies the marginal laws.
No droplet initially has an assay pocket. Its
apparatus can form only after an $S_i$ self-copy
and an $A_i$ reconstruction reaction. The total initial budget for
compartments, feedstock
and work therefore scales as $O(N)$ in unit-packet accounting.
Local packet budgets are $O(1)$. This gives no uniform bound on atomic
mass for a fixed alphabet in
which catalyst encodings grow with $N$.
\end{definition}

Let $B_N$ be the event that at least one type supports
basal self-copying, and let $R_N$ be the event that
there exists an edge $\{i,j\}$ with all eight marks
$S_i,A_i,S_j,A_j,C_{ij},F_{ij},C_{ji},F_{ji}$
present and opposite high/low profiles. The latter
is a renewable two-type CR motif. After an
internally funded $i\to j$ handoff, $j$ can
reconstruct the assay pocket and later stage and
assess $i$ again.

\begin{thm}[Distinct structural and physical emergence thresholds]\label{loc:physics-machines-3050}\label{d:rV68}
In the homogeneous family each copying channel has support probability $p_N$. With $N$ types the chance that at least one such channel is available is
\begin{equation}\label{d:vtag:33}
\Prob(B_N)=1-(1-p_N)^N .
\end{equation}
For a constant $c_2>0$ depending only on the
bounded-locality graph and profile law,
\begin{equation}\label{d:vtag:34}
1-(1-s_*p_N^8)^{a_*N}
\le \Prob(R_N)
\le c_2Np_N^8 .
\end{equation}
In the heterogeneous family, replace $p_N^8$ in
the lower and upper bounds by $a^8p_N^8$
and $b^8p_N^8$, respectively. Consequently the support threshold for
basal self-copying occurs at
$p_N\asymp N^{-1}$, while renewable CR has a
distinct threshold at $p_N\asymp N^{-1/8}$.
If $Np_N^8\to0$, $\Prob(R_N)\to0$. If
$p_N=cN^{-1/8}$ with $c>0$, $\liminf_N
\Prob(R_N)>0$. If $Np_N^8\to\infty$,
$\Prob(R_N)\to1$. Thus, throughout a broad parameter range, basal self-copying is present and the renewable CR motif is absent with high probability.

Let $T_0>0$ be a fixed time sufficient for a specified finite sequence of reactions
comprising seeding, self-copying, apparatus
assembly, variant copying, protected assay,
ligand-driven promotion, post-promotion function
and renewal of the successor apparatus.
On $R_N$, orient each such edge from the type active at the high rate in the initial regime. Write $H_N$
for the conditional probability given $R_N$ that some droplet receives one of these starting types. Set
$H_N=0$ if $R_N$ has probability zero. For any joint seed law, the probability of basal formation followed
by a renewable CR handoff in one droplet by $T_0$ is at least $\Prob(R_N)H_N q_{\rm path}(T_0)$, where
$q_{\rm path}$ is the uniform lower bound derived below. It is positive for the funded path with the specified switch windows. In particular,
when $H_N\ge1-(1-q_s/N)^N$, the event $\mathcal E_N^{\rm dyn}$ of such formation and handoff satisfies
\begin{equation}\label{d:vtag:35}
\Prob(\mathcal E_N^{\rm dyn})
\ge
\Prob(R_N)\,
 \bigl[1-(1-q_s/N)^N\bigr]\,
 q_{\rm path}(T_0).
\end{equation}
At $p_N=cN^{-1/8}$ the dynamic probability stays bounded away
from zero whenever $H_N$ does and the stated rate, work and
grace windows give a fixed positive $q_{\rm path}(T_0)$. Both
the handoff and successor renewal occur within one droplet.
\end{thm}
\begin{proof}\label{loc:physics-machines-3099}
The $S_i$ marks are independent, proving \eqref{d:vtag:33}.
For a fixed compatibility edge, the eight
required marks are independent, so its CR
motif probability is at least $s_*p_N^8$.
On the matching of at least $a_*N$ disjoint
edges, these events are independent, giving
the lower bound in \eqref{d:vtag:34}. A union bound over
at most $d_*N/2$ graph edges gives the upper
bound with $c_2=d_*/2$. Heterogeneous support
probabilities are bounded by products of
their eight lower and upper limits. The
threshold claims follow by taking logarithms
of the lower bound and applying the upper
bound. If $Np_N\to\infty$ while
$Np_N^8\to0$, equation \eqref{d:vtag:33} tends to one
and the upper bound in \eqref{d:vtag:34} tends to zero.

Expose the chemistry and seeds. If at least one starting type is present in a droplet, choose the
first such droplet and compatible edge in a fixed order. The choice makes no use of future reaction outcomes. For the
seeding factor alone, inspect the droplets in order on $R_N$. Let $h_j$ be the chance of hitting any
starting type in droplet $j$ conditional on $R_N$ and all earlier misses. Then $H_N=1-\prod_{j=1}^N(1-h_j)$,
stopping the product at a zero factor. Thus $h_j\ge q_s/N$ suffices for \eqref{d:vtag:35}. Uniform seeding, independent across droplets and independent of the chemistry, gives this inequality, as does sampling every type
once in random order when $q_s=1$. The product gives the exact test even if individual hazards
fall below $q_s/N$.\par For the selected droplet and edge $i\to j$, prescribe the following path.
The first $S_i$ self-copy precedes production
of the apparatus by $A_i$, so basal
self-production occurs before any protected
test. The $C_{ij}$ channel then stages a
variant produced by a copying error while $i$ remains operative.
A productive $j$ assay creates $L_j$ and
the generic $F_{ij}$ reaction promotes $j$.
The shared catalytic rate makes that assay
informative about $j$'s post-promotion
performance by \eqref{d:vtag:3}--\eqref{d:vtag:5}.

The $S_j,A_j$
channels restore the successor's own
construction and test capacity. On a
subsequent reverse environmental switch,
the independent $C_{ji},F_{ji}$ channels
give a positive-probability return to an
$i$-ready state. The first-passage kernel \eqref{d:vtag:8}
has positive entries in both directions. Repeating the same
return law therefore permits every finite number of renewed
handoffs, provided each new switching window and the renewed work are available as required by \eqref{d:vtag:9}. For a time-dependent law
the successive kernels must be multiplied in order. Every
required reaction has rate at least $r_*$,
and the total competing local rate is at
most $R^*$. Divide a fixed post-seed
interval into $L$ positive subintervals
of length $\delta$. The probability that
each specified reaction is the sole local
jump in its assigned subinterval is at
least $(r_*\delta e^{-R^*\delta})^L>0$.
Indeed, for one specified slot the density for a sole required jump at elapsed time $s$ is at least $e^{-R^*s}r_* e^{-R^*(\delta-s)}$. Integration and conditioning at successive slot starts give the product. Count every refill and disposal among the $L$ jumps. If the remaining waits have total length $w$ and the required grace and switch windows have conditional probability at least $u>0$, take
\[
 q_{\rm path}(T_0)=u\,(r_*\delta e^{-R^*\delta})^L e^{-R^*w}.
\] This is independent of $N$ for the fixed environmental law
and windows. Choose local work capacity at least $Lc^*$ and charge every jump. This proves the claimed bound by conditioning before execution. If the windows
or available work vary, the same argument weights each seeded configuration by its own conditional path bound, zero for an unfunded path.\par A useful estimate
without independent droplets comes from the number $Z$ of hits. Conditional Cauchy--Schwarz applied to $Z\mathbf1_{\{Z>0\}}$ gives $H_N\ge(\E[Z\mid
R_N])^2/\E[Z^2\mid R_N]$ when the denominator is positive. For example, count hits on just the first oriented motif. If the seeds are pairwise independent and drawn independently of the chemistry, this count has mean $q_s$ and second moment $q_s+(1-1/N)q_s^2$. A positive count suffices for a hit. The probability of formation and handoff therefore remains bounded away from zero at the critical scale.\par
Uniform marginals alone cannot give \eqref{d:vtag:35}. Give all droplets the same single uniform type with probability $q_s$ and no seeds otherwise, independently
of the chemistry. Any apparatus that forms requires the copying mark of this single type. Thus $\Prob(\mathcal E_N^{\rm dyn})\le q_s p_N$ in the homogeneous
family. At the critical scale this tends to zero while the right side of \eqref{d:vtag:35} has positive lower limit. The structural bounds are unaffected.
\end{proof}

The support parameter is independently measurable
from microscopic kinetics. For example, if
potential channel barriers $B$ at diversity $N$
have measured CDF $F_{B,N}$, and a channel is
operational when its
Arrhenius rate $r_0e^{-B/(k_BT)}$ is at least a
declared kinetic minimum $r_*$ under the
available free-energy budget, then
$p_N=F_{B,N}(k_BT\log(r_0/r_*))$ for a catalogue of funded channels. A separate random funding guard requires the joint probability of funding and clearing the cutoff, with independence of the resulting marks checked anew. If the rate must strictly exceed $r_*$, use the left limit of the CDF at this cutoff. Equations
\eqref{d:vtag:33}--\eqref{d:vtag:34} predict the structural scales before
observing which network succeeds. To pass to \eqref{d:vtag:35} one also needs
the seed coverage just derived. The kinetic cutoff defines an operational support
event only. A slower reaction at a positive rate
can still fire by $T_0$. Equations \eqref{d:vtag:33}--\eqref{d:vtag:34}
bound the specified supported motifs. Equation~\eqref{d:vtag:35} remains a lower bound with bounded competing
slow channels.

The all-path converse in \eqref{d:vtag:57}
uses physical exclusion instead. The exact physical
emergence probability also depends on the
measured local rates, budget, and grace
windows in $q_{\rm path}$. The theorem establishes existence within the specified families. It leaves open which natural ensembles provide the required reactions. Reflexively autocatalytic and food-generated (RAF) sets have related thresholds \citep{citeRaf}. In our setting the reactions must also allow protected staging of a candidate, an informative local test, transfer of a role and successor
renewal.

\par\Needspace{5\baselineskip}\noindent\textit{From a barrier to a probability of access.}\enspace The preceding thresholds use the probability that a reaction is available. To predict that probability from local conditions, we need a rate threshold and a distribution of contact barriers.

\begin{thm}[A local-contact origin for the support law]\label{loc:physics-machines-3195}\label{d:rV69}
An independently specified family of local
interactions can generate the independent
support marks in the preceding ensemble
without sampling those marks directly. Give every potential local
channel $r\in\{S_i,A_i,C_{ij},F_{ij}\}$ two
distinct molecular contact faces with energies
$U_r,V_r\ge0$. Across channel--face pairs,
draw the energies independently before choosing
any initial seed, environmental switch, or policy.
Here $\Phi_N$ denotes the predeclared common continuous
distribution function of $U_r+V_r$. Let the channel's
transition barrier be
$B_r=B_{0,N}+U_r+V_r$.
Whenever its reactants and one fuel packet are
present, each enabled instance of the channel has rate
$k_r=\nu\exp(-\beta B_r)$ with $\nu,\beta>0$ under the declared
activated-complex kinetic law \citep{citeEyring}.
Otherwise it is disabled. Call it operational
on the fixed formation horizon when
$k_r\ge r_*>0$. Put
\begin{equation}\label{d:vtag:35a}
b_N=\beta^{-1}\log(\nu/r_*)-B_{0,N},
\qquad
p_N=\Phi_N(b_N).
\end{equation}
For every $N$, including cutoffs outside the support of the energy sum, the eight marks required by a specified two-type
CR motif are independent Bernoulli variables of
probability $p_N$. All operational rates lie in
$[r_*,\nu e^{-\beta B_{0,N}}]$. If
$B_{0,N}$ stays in a bounded interval and
the contact-face count per type is bounded
by a constant times one plus the compatibility degree, these rates,
local memory, and local material requirements
obey the uniform bounds of the emergence
theorem. The total initial compartment and
feedstock budget remains $O(N)$ in the
declared unit-packet accounting.
Here the contact contributions to the barrier are nonnegative. The lower bound on $B_{0,N}$ and bounded numbers of enabled local instances are needed for a uniform upper bound on the total rate.

Separately, give every type an independently
sampled orientation bit $\sigma_i\in\{0,1\}$ with $\Pr(\sigma_i=1)=\pi_i$.
Its actual catalytic rate in regime $e$ is
$k_H$ if $e=\sigma_i$ and $k_L$ otherwise,
with fixed finite $k_H>k_L>0$. Equivalently,
one may give its environmental catalytic
contact face barriers $B_H<B_L$ and set
$k_H=\nu_c e^{-\beta B_H}$,
$k_L=\nu_c e^{-\beta B_L}$.
The same
catalytic contact face performs the staged
ligand-producing reaction and indispensable
post-promotion reaction. A supported $F_{ij}$
is an ordinary ligand binding and displacement
reaction with propensity proportional to the
locally produced $L_j$. It can promote a poor
candidate and does not encode the next
environmental regime. On an edge $\{i,j\}$ the probability of opposite profiles
is $h_{ij}=\pi_i(1-\pi_j)+(1-\pi_i)\pi_j$, independently of the contact
energies. Equations \eqref{d:vtag:33}--\eqref{d:vtag:35} apply with
\eqref{d:vtag:35a}, the seed coverage above and any common positive lower bound
$s_*$ on the matching probabilities. For a common fixed bias $0<\pi<1$, take
$s_*=2\pi(1-\pi)$, in particular $1/2$ for fair bits. The structural scales are still $Np_N^8\asymp1$ for CR and
$Np_N\asymp1$ for basal copying.\par More generally, put $W_N=\sum_{\{i,j\}}h_{ij}$
over all compatibility edges. Even without a positive lower bound on each
edge, $1-\exp\{-W_Np_N^8/(2d_*-1)\}\le\Prob(R_N)\le\min(1,W_Np_N^8)$.
\end{thm}
\begin{proof}\label{loc:physics-machines-3263}
The operational threshold $\nu e^{-\beta(B_{0,N}+U_r+V_r)}\ge r_*$ is equivalent to $U_r+V_r\le b_N$.
Thus each structural channel is supported
with probability $\Phi_N(b_N)=p_N$.
Distinct channel faces have independent
energies, so their support events are
independent. The displayed rate interval
follows from the support condition and
$U_r,V_r\ge0$. Bounded graph degree means
only a bounded number of contact faces are
needed per molecular type, independent of
$N$. Each reaction still consumes the
single specified work packet.
There are two disjoint ways for the endpoint bits to differ. Independence gives the two terms in $h_{ij}$.
Fair bits give $1/2$, whereas $\pi_i=\pi_j=0.9$ gives $0.18$. A union bound over the eight-mark events with
opposite bits gives the upper estimate. Colour the edges greedily, using at most $2d_*-1$ colours since an
edge touches at most $2(d_*-1)$ others. Some colour class carries weight at least $W_N/(2d_*-1)$. Its edges
are disjoint, so the probability of no qualifying edge in this class is $\prod(1-h_{ij}p_N^8)\le\exp\{-W_Np_N^8/(2d_*-1)\}$.
If all bits are identically zero, the weight vanishes and no structural support can supply an
opposite profile. The ligand-driven reaction still uses the candidate's actual production. Therefore
the preceding emergence proof applies
with the same initial droplets, seed law,
work scaling and finite time horizon after substituting
\eqref{d:vtag:35a}. In the path estimate, use the minimum
of $r_*$, $k_L$ and the positive auxiliary rate bounds.
\end{proof}

The distribution of contact energies determines the support distribution. A successful motif can thus arise without being specified in advance. This kinetic model assumes independent contact faces, an activated-complex rate law and a fixed stoichiometry for ligand displacement. We impose these physical assumptions before sampling and make no attempt to derive them from quantum chemistry.
Its unit-packet scaling does not prove that
unboundedly many distinct catalysts have
uniformly bounded atomic mass or copying
work in a fixed chemical alphabet.
The motif threshold is a prospective
prediction only when $\Phi_N,B_{0,N},\beta,\nu,r_*$
are fixed from those inputs before observing
which droplets succeed. The structural
calculation alone does not establish that
natural prebiotic molecules instantiate
this interaction family.

\subsection{How transport and exclusion produce an organisation}
\label{d:V:sec:elementary}

\noindent\textit{From a catalogue to unmarked surfaces.} 
Equations \eqref{d:vtag:33}--\eqref{d:vtag:35a} give the probability that a prescribed
set of reactions is available. Here we sample unmarked surface
material, contacts and finite strings. We
derive an event necessary for \emph{any} protected
handoff under their interactions, together with a matching sufficient
event under the specified dynamics. The threshold
comparison uses the first two moments of the number of
successful regions. The random subgraph thresholds of
\citet{citeErgraph} and the autocatalytic set
results of \citet{citeRafthreshold} motivate checking
necessity as well as abundance. Neither supplies a
formation probability for the physical process below.

\subsubsection{Local rules before any roles are assigned}
\label{d:V:sec:elementary-rules}
Fix a binary material alphabet and length $L\ge4$.
Set $N=2^L$ and take $n$ independently fed finite
regions with $cN\le n\le CN$, $0<c<C$. We also express the formation probabilities in terms of $n$ to show how they depend on the amount of material. An interval of lengths or a bounded
multiple of this number of regions gives the same
orders. All environmental pulses are common inputs
fixed independently of the geometry, material words or
previous outcomes. They deliver raw units and work,
never an assembled word, a detector or an orientation
chosen by the system's future success.

Each region consists of a finite array of parallel
lanes of hard exclusion cells, at most $m_0$ cells
in all, facing a retaining wall. The probability that at least one lane has two adjacent cells is at least
$c_g>0$. The shape may otherwise have any law on
these arrays. For example, assign each position in a bounded
box independently to void or inert solid
with probabilities in a compact subinterval of
$(0,1)$, stopping each lane at its first obstruction.
Draw a conducting contact independently at each
retaining end with probability in $[c_g',1-c_g']$.
A connected conductor transmits an impulse to
the adjacent reservoir. Other ends dump their
impulses as heat. Fixed material walls compartmentalise
the reservoirs. The resulting compartments are
passive, as the formation law permits. It supplies neither an active
boundary current nor an internally produced seal.

During initial deposition each exposed cell receives
an independent Poisson flux of grains with mean
$x$ per cell. Given the geometry and the arrival counts, draw
an independent adhesion energy for each grain. In cell $i$ a grain
can resist the wash with probability
$a_i=\Pr(U_i>E_{\rm wash})\in[a_-,a_+]$, where $0<a_-\le a_+\le1$.
At most one grain stays. Given $m$ arrivals the probability
that none can stay is $(1-a_i)^m$. Averaging over the Poisson
count gives the rough-cell probability
\begin{equation}\label{d:vtag:51}
q_i=1-\exp(-a_i x).
\end{equation}
The remaining surface has no horizontal support
against the wash. An untrapped particle exits the
lane before it can transmit an impulse. The deposition
ends before the driven phases. No subsequent pulse
adds grains. These are geometry and exclusion
conditions on all constituents, independent of
the word. A single localised binding grain has one
clamp. It can hold one rigid chain at a time.

\noindent\textit{Addition, contact and displacement.} 
The following are elementary rules for a driven
particle model. A unit chain has an oriented growing
end. A line of $L$ positions terminates extension at
a hard stop. During a feed pulse a mobile unit
attaches irreversibly to the next position using
one work quantum. When neither side is occupied, the two
colours have equal attachment rates. For adjacent aligned colours, a contact energy
difference $J$ gives an attachment rate
ratio $e^{\beta J}$ in favour of agreement. Rates
sum to $\lambda$ by a common arrival clock.
For the first $L-1$ positions choose
$\beta J=\log L+j$, $|j|\le j_0$.
The exposed last position has a bounded contact
energy with mismatch probability in
$[\rho_-,\rho_+] \subset(0,1)$, independent of
the fuel colour. Thus mutation and copying arise
from the same attachment law. Each distinct word defines a type.
A difference at a single position
changes a subsequent contact. Line growth and reading
are sequential. There is no $N$-entry copy table.

A loose line is held against lateral wash by a
neighbouring solid face or a clamped word during
extension. An empty rough face exposed to the
initial unoriented flow can initiate such a line.
After that initial pulse the feed is transverse.
The only starting bond in a transverse feed is
to a projecting end of an occupied face. Free
units leave in the wash. In both flows units
are delivered everywhere. A two-link protrusion
forms by two consecutive end attachments to an
occupied face. It acts as a spacer, holds the
growing line and breaks under the shear that
removes either of the contacting words. Each
link uses a real unit and a work packet.
An unoccupied cell makes no protrusion by itself.
Without a protrusion, the first bond
cannot form in the transverse stream. The projecting end is the last
unit of the clamped chain, so deleting the chain
deletes its attachment channel.

At full extension, a line can engage its own
clamp by pushing the occupant into the wash.
Alternatively, it can engage a free adjacent
rough clamp in contact with the spacer. These contacts compete through
independent arrivals at rates in $[\lambda_-,\lambda_+]$
whenever geometrically possible. At a single clamp, exchange occurs in
one concerted step and consumes work.
A loose line lacks the opposed contact required
for conversion. No free or partially extended
word can pass current. A mature line occupying a
neighbouring clamp is held by the two contacts of
the grain during the test exposure. Shear strips
the spent spacer. An empty neighbour has just a
passive grain. A subsequent transverse extension
again needs a protrusion grown by the occupant.
All extension windows have finite cutoffs and
unused units are discharged in the wash.

\noindent\textit{Conversion and transport.} 
Take a two-state fuel bath. The fuel colour changes
independently of every material label. A pulse
places one strained packet at exposed filled
contacts. At an opposed pair of faces, the tip
colour $t$ and fuel colour $e$ contribute interaction
energy $-J_f$ if equal and zero otherwise. A
loaded face can relax through a productive barrier
$B-J_f\mathbf1_{\{t=e\}}$ or via dissipation at rate
$b>0$. Under the stipulated activated jump law
\citep{citeEyring}, the productive conversion rate is
\begin{equation}\label{d:vtag:52}
k(t,e)=\nu e^{-\beta B}
             e^{\beta J_f\mathbf1_{\{t=e\}}}.
\end{equation}
Small heterogeneous contact perturbations that
keep the two rate intervals disjoint are permitted.
Dissipation exports the packet. Productive conversion uses the incoming
packet to store work $E$ in a short-lived
strained state of the particle.
The unstrained particle has drive $E_0$. Under the common field, all
particles attempt to slip
one cell towards the wall. For a contact with yield work $J_m$,
work balance forbids a slip when the
available work falls below $J_m$. Otherwise
the slip occurs at rate $\zeta>0$. Choose the open mechanical regime
\begin{equation}\label{d:vtag:53}
E_0<J_m<E_0+E,\qquad
 E_0+E>J_m+J_{\rm eject}
\end{equation}
including the cost of dislodging one occupant
and the two links in the last bound. A slip
into an occupied cell ejects that occupant
laterally, conserving its material in the waste
channel. The wash removes any particle that reaches a smooth cell.
At the impenetrable end a stroke is instead
taken up by the wall. Its work is passed to the
reservoir at a conducting contact. A loaded state
relaxes at rate $\ell>0$ if unused. The dry
clamp stays engaged between pulses. An expiring
load is quenched at a counted cost. These rules
apply at every position regardless of the identity
of either neighbour and regardless of whether a
move is beneficial. A fully assembled but unproductive particle can block an entire lane. Movement can also
destroy a useful particle.

The passive reservoir leaks. Over each demand
interval its essential load exceeds the unpowered
reserve and is smaller than the reserve plus one
converted wall impulse, with strict inequalities.
Equivalently, it powers an essential
one-stroke device with a finite deadline. The loss of conductance
at the sole occupied conducting end also opens the
seal. At a positive pressure differential an open
seal vents the retained work before a new single
line can be put in place. In this hard-contact
model that vent is the immediate open-boundary
transition. Simultaneous displacements have no
unsealed intermediate state. This boundary law
applies to any occupant. It determines the actual
cut set instead of designating a type as essential.

\subsubsection{Formation, transfer and the two scales}
\label{d:V:sec:formation}

\noindent\textit{Mechanical and energy conventions.} 
The attachment clock can be specified by
two propensities $\lambda w_i/(w_0+w_1)$, with
$w_i=\exp(-\beta U_i)$ for contact energies $U_i$.
Competing exponential holding times give the stated
total rate and mark law. This is a driven, irreversible
attachment model with an external wash, without a
thermal back reaction. At a grain, take the transverse
detachment threshold of a single end bond below the
wash work, and that of a completely clamped face above
it. A bond supported along its length by a wall or
adjacent growing contact remains during extension.

A transverse shear after displacement acts on the
link with no opposing support and removes it. These
strict inequalities, and the absence of an opposed
surface in the moving stream, concern geometry only.
They apply equally to a wrongly copied word. To realise
the competition between neighbouring clamps, let an
endpoint contact the rough faces within one cell of
its support during compression. Two initially empty
sites may compete. A contact uses the first available
clamp, or ejects the line from its own clamp at
the stated work cost. The conversion and motion rules
use no information about
the success of future service. At a fixed copying law, removing or
reversing the directional field or
reducing packet energy below threshold
eliminates the displacement effect. In particular \eqref{d:vtag:53} selects a mechanical range
from the independent transport law. The sampling law gives no
preference to a useful tip.

The following timing law completes the specification of the
driven medium. It applies to empty and occupied regions alike.
During a seeding interval of unit duration, first attachments to exposed
grains have independent rates in a compact positive interval.
The inlet then admits extensions only. Each subsequent feed
period has a growth interval, a short capture interval and a
wash. A loose line has just one advancing end. A feed admits
at most one initiation per face through one expendable
starting bond per pulse. The initial line terminates directly
on its grain. Later feeds use the two spacer bonds.
A completed extension can wait at the hard stop for the
capture interval. After capture, unused spacer material
returns to the wash. Each transverse interval permits only
one generation. The monomer, compression and wash ports open in
succession, imposing these restrictions in every region.
No outcome changes their timing.

Alternate short fuel and drive intervals with these feeds.
During loading the tangential field is off. During a drive
interval it is on. The conversion packet supplies the extra
work in \eqref{d:vtag:53} only through this field coupling. At an end,
the wall accepts the normal impulse during conversion. Quench
all unused strains at the drive cutoff. A continuous leak and
the wall's useful work are charged over the whole period.
The interval before the next compulsory load is the original
grace interval. Choose its reserve to pay for that interval,
with an extra wall impulse required by the next demand.
The common initial charging pulse places the wall under load.
Before the first charge the empty medium has no constitutive organisation. After charging, a vent at the only occupied conducting end is absorbing. Each successful displacement preserves the same pressurised region. Ambient fuel for growth cannot supply current through
a bare insulating wall.

The following reservoir schedule specifies how
early wall impulses affect the balance. In
units of wall work, let the useful impulse be $I>0$, let $b_0$ cover the largest
leak between demands with strict slack, and limit
stored work to $b_0+I$. Over a demand interval with
leak $j\le b_0$, require terminal draw $D_b$ with
$b_0-j<D_b<I-j$, taking $I>2b_0$.
At the common start of each interval a passive
overflow outlet drains any excess above $b_0$.
Keep that outlet open through growth and the spare
exposure. Close it only for the fixed service pulse
at the end. Use $D_b>b_0$ and $D_b<I-b_0$,
a nonempty choice when $I>2b_0$.

With one impulse
the reservoir can meet the draw and retain $b_0$
after overflow clipping, provided
$D_b+j\le I$ and the earlier interval started
at $b_0$. Without an impulse the draw is impossible.
Include all clipped work as heat. The wall is
pressurised from the first charge, with venting
on loss of the seal. The initial reserve at $b_0$
can be produced by that first conversion through
the wall. It is never restored by a pulse incident
on an empty or insulating end. Thereafter an
impulse requires the current tip on that same
wall. Early test reactions at the wall can at
most replace leakage up to $b_0$. No earlier
success pays a later compulsory demand.

Let $t_s,t_m,t_p>0$ denote the loading, tangential motion
and subsequent service windows. For a face with rate $k$,
the probability that the strained state is present at the
start of motion and the probability of service at an end are
\begin{equation}\label{d:vtag:54}
A(k)=\int_0^{t_s}k e^{-(k+b)t}e^{-\ell(t_s-t)}\,dt,\qquad
 V(k)=\int_0^{t_p}k e^{-(k+b)t}\,dt .
\end{equation}
Different service competition can be represented by replacing
$b$ in the second expression by the service loss rate.
These laws follow by conditioning on the first conversion.
Each initial fuel packet can be used only once. In particular a
nonproductive event cannot later convert the same packet.
For $\ell=0$, $A(k)=F(k,b,t_s)$ has strictly positive
derivative on every compact positive rate interval.
The integral and its derivative are continuous in $\ell$.
Choose a strictly positive interval of small $\ell$ retaining
this derivative bound. This step matters because a strain
produced very early can otherwise decay before it is read.
In fact, if $0\le\ell\le b$, the first integral is
$e^{-\ell t_s} k(1-e^{-(k+b-\ell)t_s})/(k+b-\ell)$.
Both positive factors depending on $k$ are nondecreasing and the exponential complement increases strictly. Its derivative is positive. For $\ell>b$ this argument by factorisation does not apply.

At an isolated adjacent pair with a particle on each grain,
\eqref{d:vtag:53} and the exponential slip clock give
\begin{equation}\label{d:vtag:55}
\Pr(\text{displacement}\mid\text{strain})=F(\zeta,\ell,t_m)=:d_m>0,
 \qquad
 \Pr(\text{displacement}\mid\text{no strain})=0 .
\end{equation}
The two observations are physically distinguished by the
extension of the loaded contact. The same extension supplies
the work on release. This comparison requires no prediction or externally supplied label. Mechanically relieving the
strain after conversion sets the first displacement probability
to zero while leaving the old wall current intact. Loading
with the field off, then applying this intervention, separates
the measurement from its consequence. Once seated at the end, the
same tip receives a new packet. Its conditional
success law is $V(k)$. Given the tip and drive, this fresh forced
end test is independent of the earlier contact. With the tip
held fixed and the two colours equally likely, its covariance
with the pre-move load indicator is
$(A(k_H)-A(k_L))(V(k_H)-V(k_L))/4>0$.
If the \emph{actual movement} is independent of that load and the input, its covariance with the forced service mark vanishes under the independent protocol. If movement still requires strain, its covariance with that mark is $d_m$ times the displayed covariance. An independent permission to move multiplies this last value by the permission probability.

Now take opposite tips and condition on reaching the start of loading, before the conversion race. Suppose both policies reach it with the same probability $c>0$ in either colour, so the colours remain equiprobable. With the paid displacement probability $d_m$, the conditional gain in service probability over retaining the incumbent is
\begin{equation}\label{d:vtag:56}
\tfrac12 d_m\,[A(k_H)-A(k_L)] [V(k_H)-V(k_L)]>0 .
\end{equation}
Indeed, on one draw displacement adds $V(k_H)-V(k_L)$,
and on the other it subtracts this amount. From before the common exposure the gain is $c$ times \eqref{d:vtag:56}. For service followed by renewal, multiply also by the common conditional probability of renewal given service, when this is the same on every branch. Use \eqref{d:vtag:13} with
the actual route costs for unequal factors. Increasing the slip and attachment rates
and reducing unrelated losses bring the
completion factors close to one over a paid
interval. The strict advantage then persists
for small positive cost differences. Equation~\eqref{d:vtag:56} makes no assertion at an arbitrary
test price.

\begin{thm}[Formation from the elementary contact law]\label{loc:physics-machines-3661}\label{d:rV80}
\label{d:V:thm:formation}
Use \eqref{d:vtag:51}--\eqref{d:vtag:55}, with a fixed number of common feed periods
sufficient for an initial charge, a direct renewal and two
changes of fuel colour. Use fixed alternating colours, or
independent common colour draws with a positive lower bound on
the probability of this pattern. Let $B_n$ mean actual current,
endogenous replacement of a consumed constitutive word
and retained capacity for another copy in some region.
Let $R_n$ mean an actual protected test, transfer to a
different functional type, compulsory service and endogenous
restoration of staging capacity in one continuing region.
The lower bound still holds if we also require a prior renewal of the same type and a second assessed transfer back.

For $0<x\le x_0<\infty$ put $E_1=B_n$, $E_2=R_n$ and $t_i=nx^i$. With the independent fluxes of grains (including their adhesion energies) and arbitrary dependence among regional shapes, $k_i\min(1,t_i)\le\Pr(E_i)\le\min(1,C_i t_i)$ for positive constants
independent of $n,L,x$. If only the arrival counts are independent, the thinning formula \eqref{d:vtag:51} need not hold. In that case retain the specified post-deposition kinetics conditional on the deposited pattern. Let $P_{ij}$ be the probability that in region $j$ the only rough cells are a conducting end and, for $i=2$, its immediate neighbour behind it. At $x=u n^{-1/i}$ for fixed $u>0$, even with dependent adhesion, $\liminf_n\Pr(E_i)>0$ exactly when $\liminf_n\sum_j P_{ij}>0$. The following sharper bounds hold for independent regions with these grain fluxes given the drive, and more generally under the cumulative probability test below, for constants $c_i>0$.
\begin{equation}\label{d:vtag:57}
\begin{aligned}
 1-e^{-c_1nx}&\le \Pr(B_n)\le \min(1,C_1nx),\\
 1-e^{-c_2nx^2}&\le \Pr(R_n)\le \min(1,C_2nx^2).
\end{aligned}
\end{equation}
For a random common drive the lower bounds for the specified
two changes are conditional on that drive pattern. Multiply
by its probability for unconditional lower bounds. For the
unrestricted formation events the constants can also be taken
uniformly over all binary drive strings of the fixed length
when both catalytic rates are bounded away from zero.
Thus the onset scales $x\asymp n^{-1}$ and $x\asymp n^{-1/2}$ hold even for dependent shapes.
At $x=u/\sqrt n$, $u>0$, the probability of protected transfer stays bounded away from zero.
When $nx\to\infty$ and $nx^2\to0$, a protected transfer has vanishing probability.
Self-production then occurs with probability tending to one under the first lower bound in
\eqref{d:vtag:57}, or whenever the cumulative probability test for basal production diverges.
On the two-change histories constructed for the lower bound, constitutive
operation and endogenous extension precede the first
informative exposure of a spare on that same wall.
\end{thm}

\begin{proof}\label{loc:physics-machines-3700}
A retaining grain is necessary for current. Testing a nonessential candidate
while the wall operates requires two
words to be clamped simultaneously. A loose line has
no opposed contact, and a concerted same-grain displacement
cannot test its product before takeover. With one grain
there is neither a third physical storage state nor another
current path. These statements also hold for arbitrarily
many failed attempts and for multiple lanes. By \eqref{d:vtag:51},
$q_i\le a_+ x$. Conditional independence of deposition
given geometry and the union bound give
$C_1=m_0a_+$ and $C_2=\binom{m_0}{2}a_+^2$.
This bounds every admitted route to either event.

For the lower bounds, order positions by their geometrical
coordinates before deposition. With probability at least
$c_g$ there is a lane of length at least two. The first
such lane has a conducting end with probability at least
$c_g'$. Require a grain at the end for the first bound,
and grains there and one step behind it for the second.
Require no other retained grains in that region.
Since $1-e^{-a_i x}\ge a_- e^{-a_+ x_0}x$ and each
absence has probability at least $e^{-a_+x_0}$, the
two pattern probabilities exceed constant multiples of
$x$ and $x^2$. The seeding rule is the same at every location.

The probability of one initial attachment at the wall and none behind it is at least
$(1-e^{-\lambda_-})e^{-m_0\lambda_+}$
after taking uniform bounds for the initiation rates.
The two terminal colours are equally likely on a full initial line, so the
probability of matching the first input is $1/2$.
The initial word is unselected. Let $P_{\rm body}$ denote the probability of copying the body exactly, $P_{\rm exact}$ that of also retaining the tip and $P_{\rm tip\ change}$ that of changing only the tip. For an aligned extension the independent contact competitions give
\begin{equation}\label{d:vtag:58}
P_{\rm body}\ge(1+e^{j_0}/L)^{-(L-1)}
                 \ge e^{-e^{j_0}},\qquad
 P_{\rm exact}\ge P_{\rm body}(1-\rho_+),\quad
 P_{\rm tip\ change}\ge P_{\rm body}\rho_- .
\end{equation}
The two inequalities on the right use the actual probability
of exact body copying for $P_{\rm body}$. They cover a
copy with exactly the original tip and one with exactly
the opposite tip. They sum over all possible original bodies.
The mean time for the two links and $L$ additions is
at most $(L+2)/\lambda_-$. With an extension window
$4(L+2)/\lambda_-$ the probability of finishing is at
least $3/4$ by Markov's inequality. The common arrival
rate makes colour and waiting time independent. For at
most $m_0+1$ possible capture contacts, a particular
one wins by time $t_c>0$ with probability at least
$\lambda_-(1-e^{-\lambda_-t_c})/((m_0+1)\lambda_+)$.
The probability that the wash leaves all clamped
words unchanged has a positive lower bound. The same calculation with
two bonds gives a positive uniform probability to
restore the spacer after use. This bounds the probability of success
for the entire extension even as $L$ grows.
A product of $L$ fixed single-step success bounds
would give no such conclusion.

With one grain,
a wall conversion, replacement at the same occupied
contact by an exact daughter, a second conversion and new
link growth together achieve $B_n$. With two grains this same sequence remains
possible by the capture competition. In the next
transverse feed a tip variant can now reach the
unoccupied neighbouring contact. Its predecessor
remains at the wall. The strain in \eqref{d:vtag:54} is a
precommitment physical readout, with selective
motion \eqref{d:vtag:55}. Clearing the rear word alone leaves
an operating path, since the paid old word still
has $V(k)>0$. Clearing the front word vents the
wall. After the slip the displaced word has left,
and removing the new one vents the very same wall.

A fresh end conversion services the load, and the
newly occupied end grows another two-link spacer.
It alone can initiate that growth in the isolated
configuration. On the next transverse feed it can again copy
the original body while reversing the tip.
Thus the same lower bounds apply to a second
assessment, displacement, service and spacer renewal.
Removing the new word's extension contact after
service prevents that renewal even if the passive
rear grain remains. This proves endogenous restoration
and the role asymmetry by interventions under the
same microscopic law. The decision to move uses
only the local strain. A rare conversion by the poorer word
can therefore displace a better one.

Multiply the uniform bounds, including $A(k)d_m,V(k)$ and the required charging and holding probabilities for the fixed number of cycles. Including the shape and conductor factors
gives a one-region lower bound $b_i x^i$ with $b_i>0$ uniform on compact subintervals of the admissible rate and energy ranges. These bounds use the specified drive throughout. Let $Z_i$
count successful regions. Then $\E Z_i\ge b_i t_i$. Two distinct successes require arrivals at $i$ distinct cells in each of two regions. The independent incident fluxes and the
union bound over sets of cells bound this joint probability by $D_i^2 x^{2i}$ with $D_i=\binom{m_0}{i}$. This argument even allows the shapes to coincide. Hence $\E Z_i^2\le C_i
t_i+D_i^2 t_i^2$. Cauchy--Schwarz gives $\Pr(Z_i>0)\ge b_i^2t_i/(C_i+D_i^2 t_i)$, as required.\par For the sharper statement, let $h_{ij}$ be the success probability in region
$j$ conditional on failures in all preceding regions, for event $E_i$. Put $A_i=-\sum_j\log(1-h_{ij})$, with $A_i=\infty$ at a certain hit. The chain rule gives $\Pr(E_i)=1-e^{-A_i}$.
Thus the lower bound in \eqref{d:vtag:57} holds exactly when $A_i\ge c_i t_i$, and probability tends to one exactly when $A_i\to\infty$. Independence gives $h_{ij}\ge b_i x^i$.
A uniform conditional bound after previous failures gives the same estimate.\par One can also check the geometry directly. Given the shapes, let $M_i$ count regions with a lane of at least $i$
cells. For $i=1$ the same-grain construction needs just the end cell. For $i=2$ use the adjacent pair. With independent local draws given the shapes and drive, retaining the
conductor factor, the construction gives $\Pr(E_i)\ge1-\E\exp(-b'_i M_i x^i)$ for some $b'_i>0$. This recovers the exponential estimate whenever $M_i\ge\epsilon n$ almost surely
for fixed $\epsilon>0$. In particular the basal conclusion holds if every region has an exposed end.\par Independent feeding alone cannot give both exponential bounds. Toss one
fair coin for the whole array. Give every region one lane, of length one on heads and two on tails. Each region meets the marginal shape requirement and can have independent
conductors and feeds. On heads a spare cannot be assessed. Thus $\Pr(R_n)\le1/2$ even as $nx^2\to\infty$. If wholly obstructed regions are allowed, replacing length one by zero
likewise precludes certain basal formation in the limit. The exponents describe the specified amount of material. Merely increasing the number of labels at fixed volume would imply no such scaling with $N$.\par If only arrival counts are independent, write $\mu_i=\E Z_i$. The arrival bound still gives $\mu_i^2/(\mu_i+D_i^2t_i^2)\le\Pr(E_i)\le\min(1,\mu_i)$ for $\mu_i>0$, with probability zero otherwise. Thus, when $t_i$ is bounded above and away from zero, the probability remains bounded away from zero exactly when $\mu_i$ does. This can be assessed before the first word forms. The local construction after deposition gives $\mu_i\ge c\sum_j P_{ij}$ for some $c>0$. With exactly one rough cell, current requires a conducting end. With exactly two, a tested spare must also be clamped one cell behind that end, since slip is towards the wall and a smooth cell loses its occupant. All remaining successes need at least $i+1$ arrivals. Hence $\mu_i\le\sum_j P_{ij}+n(m_0x)^{i+1}/(i+1)!$ by the Poisson factorial moment. The remainder vanishes at the stated scale. This proves the equivalence. For $i=1$, suppose the probability that a lone grain adheres is at least $a_-$ conditional on the geometry and counts. One arrival at the selected conducting end and none elsewhere then gives $P_{1j}\ge c_gc_g'a_-x e^{-m_0x}$. Thus the basal scale survives arbitrary dependence among these adhesion choices.\par To see why single-cell probabilities alone do not suffice, take one two-cell lane in every region. Give the first incident grains in the two cells opposite fair adhesion bits and every later grain an independent fair bit, independently of counts. Each cell still satisfies \eqref{d:vtag:51} with $a_i=1/2$. Retention in both cells now requires at least three arrivals in the lane. The third factorial moment of a Poisson count of mean $2x$ gives $\Pr(R_n)\le n(2x)^3/6$, tending to zero at $x=u/\sqrt n$.
\end{proof}

\noindent\textit{Time, work, material and storage in \eqref{d:vtag:57}.}
Take finitely many activation, capture, conversion and
drive windows per round. Each site has length $L$,
at most one mobile line, one rigid line and two spacer
units, and a fixed number of latches and pulse counters
of $O(\log L)$ bits per region. A body is encoded by
its $L$ actual colours. To implement the growing contact
energy in \eqref{d:vtag:58}, one may use
$\lceil\log_2 L\rceil$ identical contacts of energy
$k_BT\log 2$ at each matched position. Then
$j\in[0,\log 2)$. A bounded perturbation of their total
still leaves $|j|$ uniformly bounded. The work budget includes this increase in contact energy.

Allow a unit of mechanical work $w_L$ between two
positive multiples of $L(1+\log L)$ for each whole-line
stroke and a cost bounded by $c(1+\log L)$ for each
attached or released position. Take the work and yield
levels in \eqref{d:vtag:53} in units of $w_L$. The full energy of
a charged packet and the drive is imported, and the
unused work leaves as heat. Material lost on extension,
ejection or quench leaves as waste. Any residual
material remains in the occupancy count.

Budget $O(L(1+\log L))$ material units per region
for the line, its contacts, drive components, reservoir
and the bounded feed pulses. A shutter can stop the Poisson
flux once the first grain adheres. To impose
a deterministic finite bound on even rejected incoming
grains, close each inlet after $m_g\ge1$ impacts,
count all rejections, and replace \eqref{d:vtag:51} by
$1-\mathbb E[(1-a_i)^{\min(\mathrm{Pois}(x),m_g)}]$.
The probability that the first incident grain adheres gives the lower bound $a_-(1-e^{-x})$. The uncapped law still provides the upper bound. These bounds preserve \eqref{d:vtag:57} with the lower constant adjusted for the cap. An extension port closes after at most $L+2$ paid arrivals. In the rigid-body contact model the power needed for actuation in each window is distributed across the parallel contacts. Give each contact bounded
idle power and, conservatively, budget the full
$O(L(1+\log L))$ at each of $O(L)$ time units.

This allows all leak, wash, clock, sensing and idle
debits and bounds total work by
$O(n L^2(1+\log L))$, total material and physical
storage by $O(n L(1+\log L))$ and elapsed time by
$O(L)$ under parallel feed. Supply idle power directly
from the declared drive. Only the single demand
reservoir requires wall current. For a finite number
of periods with continuous leaks choose leak per unit
time proportional to $w_L/L$, and the load gap less
than one impulse as specified above. The hard clamps
are stable between pulses. If loss occurs throughout the growth windows,
a total regional loss rate of at most $c'/L$
preserves a constant lower bound on survival.
Each of these scalings is fixed before sampling.
These estimates concern neither a natural chemical limit nor a limit at fixed volume.

\subsubsection{Implementing the controller on a formed lane}
\label{d:V:sec:composition}

The contact calculation establishes that a region can both replace a spent part and transfer its role. To implement the earlier learning rule, the same region must also keep records, test candidate settings and move the setting that carries the load.
\par\Needspace{6\baselineskip}
\begin{thm}[Physical implementation on a common lane]\label{loc:physics-machines-3866}\label{d:rV81}
\label{d:V:thm:physical-product}
The formed two-grain lane admits the controlled
catalytic process of Section~\ref{d:V:sec:recovery}, with its
actual commissioning probability. The formation law does
not require a controller. In the controlled extension, the budget for every
region includes identical finite, initially
blank hardware for learning and for the ports. Conditional on the material
geometry, the system can reach the funded operating class,
operate in both orientations and complete the returns of \eqref{d:vtag:50}
on that same lane. For any fixed finite number of required turnovers the probability that at least one of the $n$ regions
completes this entire sequence stays bounded away from zero at
$x=u/\sqrt n$ under the grain fluxes of Theorem~\ref{d:rV80}, even for dependent shapes. More
generally, with independent incident counts and possibly dependent adhesion the exact condition
at this scale is $\liminf_n\sum_j P_{2j}>0$. For the learning result we assume that each region has the electronics and its program. The formation result establishes how the material capacity arises.
\end{thm}

\begin{proof}\label{loc:physics-machines-3884}
Equip every region with identical read, drive and
test contacts, initially disabled by an open circuit. Until the common formation periods end,
the projected process on the material
variables follows the elementary law exactly.
No region is chosen for wiring after observing success.
The subsequent common feed supplies the old-duty grace
and opens the same controls on every region. A physical
contact without a seal or a viable source simply fails
its guards. The continuing wall, its conducting position
and its current word are never exchanged with those of
another region. The following explicit correspondence
also specifies the time spent in the intermediate states.

The tip at the conducting end is $c$, a side extension
is a partial build, the captured rear word is $p$, the
two-link projection enables the copy and carries the
spacer, and a still strained or unreacted fuel contact
has its own occupied state. Retain the intermediate
positions and the two distinct load flags in the
physical kernel. In the notation of \eqref{d:vtag:1}, $\chi$
denotes the \emph{unreacted} load. A productive jump
reduces $\chi$, exports spent fuel, and stores the
converted work in the mechanical contact. Expiry
dissipates that work. The spacer is spent upon
shear. On an unsuccessful exposure it can be restored
by two end additions on the incumbent. On a
displacement only the successor can do this.
The work and time of these two additions are
the renewal cost in \eqref{d:vtag:49}. Pulse the end apparatus
once per enabled extension. A fixed activation cost
is drawn on the first bond. Only the conditional
law of the two-link completion is used. It need
not have an exponential holding time.

During a controlled build, keep the front compression
inlet closed, so direct displacements are disabled.
Expose the neighbouring capture contact only. This uses the control that distinguishes
assembly from promotion in \eqref{d:vtag:1}. The
generic mechanical switch closes a port for any word.
It has no input about which tip will succeed.
Read the two actual tips at a paid contact comparison.
A mismatch means that the new tip
is \emph{different from the incumbent
tip}, irrespective of the bath. If the tips agree, wash the copy away, replace
the links and repeat the rear assembly. The
per-attempt probability of a different tip exceeds
a constant $p_d>0$ from \eqref{d:vtag:58}, growth and capture.

For $j$ preallocated attempts, conditional multiplication at successive intact starts bounds the probability of $j$ misses on a preserved wall by $(1-p_d)^j$. Charge any earlier loss of the wall separately.
Charge each wash, precursor, comparison, delay
and consumed link. Early success waits for the
common tick. Misses contribute to the zero report.
For the higher reliability needed here, increase
the growth windows to $M(L+2)/\lambda_-$ with
$1/M$ below the required per-group allowance.
A completed copy operates if it has the
required tip, even if its body differs. A binary test of physical fit at the
tip suffices to read the contact. It requires
no search over words.

Hold the slip field off while the apparatus runs
the fixed paired tests. Load the rear contact near
the end of the prefix. Its reaction has the same
two competing rates as an end demand with the
declared loss rate. Equation~\eqref{d:vtag:54} gives the stored
productive event. Equations \eqref{d:vtag:3}--\eqref{d:vtag:5} apply before
relaxation and \eqref{d:vtag:54} accounts for the nonzero
loss before the strobe. The promotion pulse on
the high line is a paid release of the mechanical
drive. Over any further holding time $w$ before commitment the strain survives with probability $e^{-\ell w}$. Conditional on that survival, \eqref{d:vtag:55} gives the probability of displacement. A spent
or relaxed rear charge cannot displace the front.
When the incumbent is retained, the wash removes
any remaining rear word. Link replacement,
terminal service and closure of the trial follow.

A post-promotion stimulus uses the new tip,
giving \eqref{d:vtag:54} even though a particle with a low
rate could have moved. Thus the same interventions
and causal roles used for \eqref{d:vtag:8} hold on the physical
wall. Equations \eqref{d:vtag:8},\eqref{d:vtag:32y} apply with the added
phases. One may use the timed hitting law or
multiply the actual successive reaction kernels.
Replacing the entire growth interval by an
exponential channel with its mean time would
generally give an incorrect law.

An exact finite interface to \eqref{d:vtag:1} retains a
spacer-ready flag and an engaged support flag.
During rear capture the projection holds the line
until the drive or discard shear. If it is consumed
earlier, two further paid attachments restore it
before a new action. During promotion the
apparatus is engaged, $\chi=0$, and a jump
at $\zeta$ is enabled only while the opposed
contact remains strained. Thus \eqref{d:vtag:1} is used with
the pressure and contact guards of the refined
state. On an unsuccessful test, quench, wash
and the actual two-link renewal are required
before marking the original apparatus ready.
Dry control tests on copies leave the projection on the installed line in place.

To make an auxiliary shell with a prescribed constructor, first copy the actual tip using
the same extension law. Wash and retry at most
a fixed number of times until the required
equality or inequality of observed tips holds.
Both success probabilities have strictly
positive lower bounds by \eqref{d:vtag:58}. A single growing
auxiliary line is enough. Its load and isolated
test demand draw on separate, counted imports.
Only the focal conductor can supply the focal
reservoir.

The parameters can satisfy all the conditions simultaneously. Fix the
statistical and auxiliary loss budgets first. Reduce the lower service rate
while keeping it positive and
increase the higher rate so that $V(k_L)<.001$, $V(k_H)>.999$ and the probability of loading at the high
rate without relaxation is within
$\epsilon/64$ of one. Use the low-rate subinterval
in Theorem~\ref{d:V:thm:step} for both $A$ and $V$,
choosing the low rate in the interior at $\ell=0$
and then taking $\ell>0$ small. The two rates
can be set in \eqref{d:vtag:52}
by first selecting $B,\nu$ and then $J_f$ with
$\nu>k_H$. Fix $\ell>0$ small enough for \eqref{d:vtag:54}
and the actual storage time, and take $\zeta$
large enough for \eqref{d:vtag:55} to miss with probability
below its subshare.

The preceding $j,M$ bounds apply
to ordinary growth failures. Split the allowances
of Lemma~\ref{d:V:lem:funded} over these groups before
choosing the times. Match the calibrated chambers
by the same elementary rules and the same reservoir
loads. In particular a measurement of arrival rates
alone would miss the relaxation error in \eqref{d:vtag:54}.
A terminal return also requires a paid physical
check that the replacement succeeded. If the check or link regrowth
fails, the return receives no tag.
The initial precharge, extension, read and renewal
operations draw only from the same boundary imports
and their charged work counters. In \eqref{d:vtag:49}, a separate compartment
accounts for work stored in a strained
contact until it is spent or dissipated. The drive cannot bypass the
indispensable current port. Costs and elapsed times
of the calibration and test modules are added to
the material formation costs, even in a region
that never opens the subsequent control ports.

For the joint asymptotic result, fix the number of frames
and the finite precision of the controller, allowing
only the work and position counters to vary in width.
The two rate responses of \eqref{d:vtag:52} depend on the
physical tip, so these counts do not grow with
the word alphabet. Choose $W_C+2$ to be a multiple
of $1000$ exceeding a sufficiently
large fixed multiple of $L^2(1+\log L)$ and the circuit cost
bound of Lemma~\ref{d:V:lem:funded}. Taking the next such multiple of $1000$ above the material budget with this fixed prefactor suffices for large $L$, since the circuit work is polynomial in $1+\log L$. The two scaled
repair debits on actual copies are drawn from their
own counted imported stores. Allow the same
growth and occupation resources for every
calibration shell. The passive high-rate fill
and the bounded-power growth intervals can
be distinct phases. For example, take a fill intensity
exceeding $W_C\log(2JW_C/z)/t$
during a filling phase of duration $t$. Include the
capacity of that supply and its actual packet
count, even though no more than $W_C$ net
packets fit in a fill. The construction imposes no uniform bound on instantaneous external power.

For commissioning and service choose one common
old-duty interval long enough for the largest
fixed number of acquisition and retrial frames,
with all slots, waits and dummy loads included.
In particular its duration is at most $c_A(L+2)$
for a finite, possibly large $c_A$ independent of
geometry. These input frames operate the separate
test ports. During this interval the last formed
wall remains under pressure. Take the positive
leak rate below $b_0/[2c_A(L+2)]$ in the same
work units, with the corresponding bound for
each ordinary interval, including the complete
controlled preparation and record service.
This choice is common to all regions, including
empty ones, and is fixed before initial formation.

Old-duty loads are paid from the counted auxiliary
reserve. They cannot replenish the wall. The
first controlled demand needs its own impulse,
and all later inter-demand intervals again
start at the overflow level. Thus the original
grace cannot be used repeatedly without actual
service. One may increase the constant in $W_C$
to reserve the sum of all intervening debits.
The bounded period counter is recycled by the
common drive, independently of success.

Place the long copy intervals before the short
stored strain and repair windows. Hazards in
the long preparation phases can scale inversely
with duration while retaining the fixed integrated
holding hazard of \eqref{d:vtag:48}. Take $a$ positive with
$aD$ below the preceding common limits. With
a fixed number of windows per frame these choices
cost $O(L^2(1+\log L))$ work per region per
frame, plus the charged bit operations, and
$O(L)$ physical growth time. The elementary
formation estimates hold uniformly under those
bounds. To fix the units in this scaling, $T$ in
the exchange interface is measured on its own
clock and can be fixed independently of $L$.

A compression slot may last $O(L)$ in the catalytic
interface. A fixed number of operations on words
of width $O(\log L)$ in a fixed short slot can
use a positive per-bit duration decreasing as
the inverse of its circuit length, charged at
the full bit cost. The construction assumes no
uniform bound on clock speed. The raw history length in \eqref{d:vtag:32dp} is fixed
independently of the molecular length $L$.
For the controlled extension count all fuel
and waste packets as material too. For a fixed number of required returns the total admitted material and an upper bound on storage, including
the work reservoir at packet resolution and
all auxiliary shells, are $O(n L^2(1+\log L))$.
For every positive finite mean, an uncapped Poisson input allows arbitrarily many rejections with positive probability. The deterministic material bound counts admitted packets. To count all impacts, impose the specified finite shutters.
The earlier smaller material bound concerns
the elementary medium without these additional
stores. At each finite diversity the continuous
choices have strict slack. The statement does
not require a diversity-independent positive
instantaneous switching rate.

Let $p_A$ be the lower bound on commissioning from
Lemma~\ref{d:V:lem:funded} after subtracting the coverage budget.
Choose the parameters so that this bound is positive. For $r$ required joint reversals, consider
the event that each of the first $r$ fair
draws reverses the preceding orientation. Conditional
on an initial successful formation history, this
has probability $2^{-r}$. If the input draws
are common across regions, first fix a terminal
formed tip in the constructive lower event
(cost at most a fixed factor in \eqref{d:vtag:58}), and fix
the corresponding alternating drive. For common
acquisition frames retain the entire input string $F$. The local two-grain
construction, \eqref{d:vtag:48} and \eqref{d:vtag:50} give a positive
lower bound for the conditional probability of formation, covered
commissioning and $r$ turnovers given the requisite local pattern,
averaged over $F$. Include the factor for the specified reversals once.
The independent grain fluxes give the indicated pattern probability of at least a constant times $x^2$. Hence the
complete event in each region has probability at least $b x^2$, with
$b>0$ for fixed $r$.\par Let $Z$ count regions completing that history.
Regardless of shared shapes or drive, two successes require two incident
grains in each of two independently fed regions. With $t=nx^2$ the
preceding second-moment proof gives $\Pr(Z>0)\ge b^2 t/(C_2+D_2^2t)$. In particular, at the stated scale the
probability stays bounded away from zero
without conditioning on a selected drive. With dependent adhesion, the same subsequent construction gives $\E Z\ge c\sum_j P_{2j}$ for some $c>0$. The preceding factorial moment upper bound still applies since a complete history requires the protected transfer. The two moment bounds with $\mu_2$ replaced by $\E Z$ therefore prove the same exact test.\par For comparison, when local draws
are independent given $F$, let $c_g''x^2$ bound each pattern probability
from below. Write $p_j(F)$ for the subsequent conditional probability
given that pattern and $F$. Their average $P(F)$ lies in $[0,1]$ and has
expectation at least $c_*>0$ by the local calculation. Thus $\Pr(P(F)\ge
c_*/2)\ge c_*/2$. On this event the conditional probability of no complete
history is at most $\exp(-c_g''t c_*/2)$ by multiplying the conditional
miss probabilities. Averaging over the drive gives the lower bound
\begin{equation}\label{d:vtag:59}
\frac{c_*}{2}
 \left[1-\exp\{-c_g''n x^2 c_*/2\}\right] .
\end{equation}
The same form follows for dependent shapes with possibly smaller constants. Indeed, set
$k=b^2/(C_2+D_2^2)$, decrease $c_*$ until $c_*/2\le k$ and $c_g'' c_*/2\le1$, and use $1-e^{-v}\le\min(1,v)$ in
\eqref{d:vtag:59}. Its right side is at most $k\min(1,t)$, covered by the second-moment bound. The
two-grain necessity gives the matching onset order. The entire history belongs to one continuing region.
\end{proof}

\subsubsection{Which material trials does the learned table replace?}
\label{d:V:sec:virtual-joined}

The controller has paid to build a table of responses. We compare reading it with repeating the physical trial. Both procedures retain the diagnostic used to assess the present context.

\begin{thm}[Replacing a trial on a return path]\label{loc:physics-machines-4170}\label{d:rV82}
\label{d:V:thm:substitution}
In the recovery experiment, replacing a physical comparison of two future service actions with a paid prediction can improve or reduce the value of the full policy, depending on costs. All material
evidence required for release, and the assessed spare
on a catalytic change, remain in both routes. A controller
using the same paid finite information and the same
state-transition costs can tie the predictor by implementing
the same conditional choices.
\end{thm}

\begin{proof}\label{loc:physics-machines-4182}
Use the same initial physical law, detent and records for both programs. Neither receives a free cue. Consider two programs
in the paid library. Program $M$ is \eqref{d:vtag:40}--\eqref{d:vtag:50}. From the early probe configuration, its private model
predicts the conditional difference in final
service success between switching and retaining the
incumbent. It uses the paid estimates of the joint
numerators and denominators together with the report. On the covered event the interval for the executable change, including fallback, is strictly positive on $Y=1$ and strictly negative on $Y=0$. The latter effect can be measured
while the target remains protected.
In $C$ use the complete low-report comparison
in Theorem~\ref{d:V:thm:step}, including any incumbent
survival on a refused move. In $X$ the wrong
detent has survival below $.055$. Include the
forced comparisons on both lines in the finite
acquisition list. Score service, survival and the
renewal tag separately on every outcome.

Program $P$ measures this contrast again on the current
load before deciding. In addition to the common protected
comparison it exposes fresh test copies to the complete
service demand with the two settings, including the
applicable physical spare. The added trials therefore
assess both actuators and terminal service. They can reveal a reversal of a previously learned relation. At a fixed orientation, let $D'_j$ be the success
mark of the alternate setting minus that of the installed setting in trial $j$. The
matched-versus-mismatched bounds above imply
$\mathbb E[D'_j\mid B=1]>.75$ and
$\mathbb E[D'_j\mid B=0]<-.75$ for complete
prepared service trials. Use the same typed variants
on both branches during test preparation. A fresh alternative is prepared for testing even if the foreground spare failed.
Prescribe the serving piece itself on each prepared arm. A refused attempt which leaves the incumbent working cannot be scored as forced service by the alternative. In $C$ the matched rate product exceeds $.815(.999)$ and the wrong tip's factor is below $.001$. In $X$ the gap exceeds $.95(.998)-.055$. Both leave strict slack above $.75$ for the stated preparation and switching allowances.

The trial is a
forced physical comparison with a prescribed detent,
outside the target registry. As before, any missing
test suppresses a positive report. Use \eqref{d:vtag:42} with
the additional condition $\bar D'_m>0$. The fixed
joint comparator emits its one report at its own
preset strobe and has no separate early readout.
After a reversal, the additional probability of
a miss in the absence of other faults is at most $e^{-m(.75)^2/2}$. The extra condition
cannot introduce a false positive on a stay.

Reserve these additional slots before fixing the
common counts and resource cap. A service trial
uses the post-report interval, with the projected
write forced privately. It does not recursively
execute any diagnostic prefix. The supply is selected
before the last rear strain is loaded. For $X$ use
the same $T$ for both programs, reserving $m$
unit-duration action slots with the conditional
prefix survival of the service copies priced separately.
One can expose the copies in the short fixture and
include the missing $T$-exposure as a transfer error
bounded by $1-e^{-\mu_0T}$. This only changes the
$.75$ bound by the already available slack.
Alternatively, for the binary comparison alone, use
the common short exposure in both arms. Their
positive common factor cancels from the sign.

The $M$ estimates at the long horizon still use
the actual paid action law. In $C$ the service
tests include the repair deadline. Both programs
pay their respective activation, memory, readout
and postprocessing costs. Include the two report
laws separately in the commissioning experiment,
using \eqref{d:vtag:40} conditional on the independent foreground
exposure survival below. Increase $m$ and the
preparation reliability to keep the extra live
errors below $\epsilon/8$, tightening the earlier
split by the same amount. This gives the same
two conditional leaf checks, including $P$'s
larger silent branch. The extra survival factor
acts before the report.

To account for time and risk, operate a loaded
terminal test port for a total exposure
$\tau_p$ in place of a memory read taking
$\tau_m<\tau_p$. Its additional independent
constructor-loss clock has rate $h_T$ while
the port is live, as in \eqref{d:vtag:18b}. Choose
\begin{equation}\label{d:vtag:60}
e^{-h_T\tau_p}\in(.84,.86),\qquad
  e^{-h_T\tau_m}>1-\epsilon/128 .
\end{equation}
Choose $\tau_m/\tau_p$ sufficiently small first.
The fixed common deadline includes room for both
exposures. During the unused part of the window
the loaded port is shut, and ordinary maintenance
and the ordinary constructor clock continue.
The high-power exposure is charged on all branches,
including unsuccessful tests. The ordinary counterpart
of the load in \eqref{d:vtag:39} is unchanged. For the new test program, multiply
the prefix kernel by the probability
of surviving this exposure. For this instrument the independent exposure factor cancels between numerator and denominator of the posterior. The additional veto itself changes the report law. This charges for the additional test risk in the CR comparison while leaving the post-report gate unchanged. It can equally be realised by a
longer wait under an incumbent hazard when the
test windows allow it.

Even granting correct actions and no other overhead,
$P$ has per-attempt continuation at most
$.86(.819)+.001<.706$ in $C$ and $.86$ in $X$.
In $C$ the upper bound uses the two indispensable
repairs with maximum rates $50,5$ at the installed
and accepted detents. The small extra term covers
within-cycle changes. In $X$ use the elementary
upper bound one after the port. Both maxima are
below the lower values of $M$, by more than twice
the certificate widths. The transfer assay in $P$
can affect the decision. On histories with a completed early alarm
and an unfavourable fresh block it changes the choice,
an event of positive probability at finite rates.
Both controllers must pay all remaining relearning,
diagnosis and protection costs. Thus the learned predictor can replace a specific trial of future service during the same admitted cycle.

For work, omit identical duties on both sides.
Charge memory retention, evaluation of both programs
and predictor reads in $c_m$, and use a strict lower
bound $c_p$ on the additional precommitted material
trial cost during a complete attempt. A physical port
activation requires an independently specified
preparation packet even when the subsequent measurement
fails. Increasing that finite charge and scaling
the work caps as in \eqref{d:vtag:49} gives $c_m<c_p$.
This is compatible with a logarithmic dependence
of the word widths on the new cap. Give both programs
the same initial supply and opportunity to store
data. For a finite comparison over $t$ funded
returns, even if $P$ receives free initialisation, a
sufficient condition for the crossover is
\begin{equation}\label{d:vtag:61}
t>\max\left\{
 \frac{C_A}{c_p-c_m},\
 \frac{\log(1/p_A)}{\log(l_i/u_i)}
 \right\},\quad
 (l_C,u_C)=(.79,.706),\quad(l_X,u_X)=(.91,.86).
\end{equation}
Here $C_A$ bounds all the route-specific acquisition
work, and $p_A$ is the joint probability of coverage and
commissioning on the operational geometry. Apply \eqref{d:vtag:50}
on each covered ready row and upper bound the
material kernel row by $u_i$. This gives
$p_A l_i^t>u_i^t$. The cost comparison uses the budgets for
completing that horizon. The two kernels
account separately for actual failures. No fresh estimate or
free restart occurs between returns. Conversely, sufficiently expensive initial storage can erase this advantage. For example a mandatory model-write
exposure with survival $s_M$ gives the upper bound
$s_M$ on initial success. Choosing it below the
positive one-cycle lower bound of $P$ reverses the
one-cycle comparison.

Finally, consider a controller that responds to its observation history and has precisely
the same observation bus, word limits, primitive
costs, private randomness and physical action limits.
Copy the \emph{transition function} on the finite
record, counter and interval words. It can update
those words and select actions with identical
operations. By induction on the paid instruction
index the joint marked kernels, error probabilities
and resource expenditures coincide. Conversely, any
such algorithm with at most $b$ retained
bits is a transducer with at most $2^b$ states
between observations. Compiling it into the same
state-transition representation preserves its
costs when the same primitives are used. The two representations therefore have the same attainable values under these matched conditions. Neither policy is thereby shown
to be universally optimal.

For the narrower two-cue context of \eqref{d:vtag:18a}, randomise
the initially unknown permutation fairly, and allow
the same paid training data and then one fresh cue
with no further assay. A controller carrying zero bits
of the training history across that boundary has the
same fresh cue law under both permutations. Each
choice succeeds in identifying the correct orientation
with probability $1/2$ averaged over the permutations.
With one retained bit, the unconditional
probability of both acquisition and a correct
decision under the ordering test is at least $S_A-\delta_n$. In the stated positive-gap
case one can make this greater than $1/2$ and
pay the bit's upkeep by \eqref{d:vtag:18b}--\eqref{d:vtag:18c}.
This explains exactly which information transfer
a low-memory restriction excludes. The cue is
never introduced into the no-cue comparison \eqref{d:vtag:50}.
\end{proof}

\subsubsection{Threat, allocation and the identity of the individual}
\label{d:V:sec:intervention}

A controller that reduces decision costs can still devote resources to the wrong measurement. We vary the probability of a threatened reversal and the extent to which the proposed update conflicts with a protected response.

\begin{prop}[Threat, allocation and intervention]\label{loc:physics-machines-4387}\label{d:rV83}
In both interfaces the same controller can allocate an
earlier comparison block to a low-surprisal danger signal,
while independent fair symbols leave the allocation
unchanged. In a matched four-cell intervention the controller starts the release test for a protected record only in the high-threat, low-compatibility cell. Actual release still requires a positive report and the subsequent checks.
\end{prop}
\begin{proof}\label{loc:physics-machines-4395}
Retain the fair no-cue experiment of \eqref{d:vtag:50}. For the
sensor intervention use a separate stationary input
condition at the same ports. Let a raw bit be one
with probability $1-\varepsilon_c$, close to one.
Conditional on the bit, the probability $p$ of
a challenge opposite the installed orientation
is $.35$ for bit one and $.005$ for bit zero. This can be implemented by the
preceding supply orientation and a noisy precursor
of the next input change at a matched ready state.
The precursor gives advance warning without revealing the outcome. The other raw bits are independent fair
coins on disjoint wires. Randomise all wire positions
and charge the read of each at the matched time.
The controller knows neither which wire carries the signal nor the two conditional probabilities. Use
\eqref{d:vtag:32b} with the actual Bernoulli event of a failure
in the protected route fixture on the installed
detent. Its means are
\begin{equation}\label{d:vtag:62}
1-C_R[(1-p)R_5+pR_3],\qquad
 1-R[.95(1-p)+.05p]
\end{equation}
respectively. Each independent wire has zero
conditional contrast, and varying only its noise generator
leaves the response unchanged. The first
contrast exceeds $.027$ and the second exceeds $.30$.
With certified absolute response error below $.002$
and paid balanced counts, \eqref{d:vtag:32b} identifies the
predictive wire. Each raw value has positive frequency.
For any finite required count $m$ and minimum frequency
$f>0$, $l$ independent frames miss a count with
probability at most $\exp[-2l(f-m/l)^2]$ for $lf>m$.
Allocate this error over all cells and pay for those
frames as in Lemma~\ref{d:V:lem:funded}. Each budget is finite as surprisal
approaches zero. The budgets need not remain
uniformly bounded as $f$ vanishes.

Both predicted threats are above $.185$ at $.35$
and below $.185$ at $.005$. At the common precursor,
when current damage and work are unchanged, the paid
round-robin schedule changes from the ordinary
surveillance interval $2T$ to an immediate block
completed within $T$ in $X$, or the corresponding
pre-demand slot in $C$. Here $2T$ is the maximum
idle recheck interval. The fixed demand deadline
always takes priority. Maintain one
paid countdown to the next routine coupon on
each eligible port. Under \hyperref[d:release:eligibility]{the release-assay eligibility rule}, a certified threat above $.185$ at the active route starts the next available paid block before that coupon. No productive stage mark supplies a separate trigger here.
If the demand arrives first, a quiet cell uses
direct control. Include the countdown and
read in the common prefix in both arms.

The shorter interval follows
from eligibility and the next available diagnostic
slot. The pre-demand comparison strictly improves
survival. Indeed, the report bound \eqref{d:vtag:40} now uses the
prior odds, so either reporting error conditional on
a live line is at most
$.65\epsilon/[.35(1-\epsilon)]$. The old direct
choice has value below $.66$ and the verified
comparison still exceeds $.79$ or $.91$. This
justifies spending on the block by \eqref{d:vtag:32t}.
On the quiet input, the direct matched branch already meets all four minimum
requirements. The challenger is ineligible and no release is attempted.
An independent wire has higher surprisal than
the common bit and no effect on the choice.
All additional exposed cells use fresh joint
calibration, charged before the intervention.
The fair-draw experiment does not borrow this cue.

For the other intervention, compare the paid
registry after its first commitment with the
same registry after a second valid commitment. Both are reachable by stopping
commissioning at the respective boundaries. For a
matched comparison reserve both slots, budget a
second validation in each arm, and in the control
spend the same budget on independent sham exposures
in place of the second fit and validation. No protected
item is erased and no certified transfer request is
left outstanding. In this
intervention use a fresh complete decision frame
at the end of the matched prefixes.

Take as the
observable $G$ the number of paid operations
routing a conflict to the shadow comparison,
accumulating the release statistic and checking
it against the still-active registry. Include
the setup operations even on a missed report.
This can be recorded by a physical counter in
\eqref{d:vtag:49}. Ordinary actuator assessment on an
uncommitted direction uses the same samples when
needed but incurs no release transaction.
Specifically, offer the same
fixed paired service sensor as a coupon program to an uncommitted
controller. Its signal condition is \eqref{d:vtag:42}, with
the same physical readiness tests. Use the
uncommitted route and its alternate as the two
test settings. No e-process is started on that
route.

In the high-threat cell the comparison
and \eqref{d:vtag:47} pass with the stable projection
already in place. On silence, the
enumeration also includes the unprotected swap. The measured
losses on that line exclude it by \eqref{d:vtag:32f}.
On a quiet cell the direct choice has no need
for a release. If an ordinary comparison on an
uncommitted coordinate is also offered at that
input, include its two cells in the calibration.
Their denominator lower bound is
$.005(.84)(1-\epsilon)>.004$. Use $.004$ in
place of $.25$ in the ratio bound and shrink
the error accordingly. For these extra cells set
the design error in \eqref{d:vtag:40} below
$\min(\epsilon,10^{-6})$ before fixing the
common counts. The larger prior odds then give
conditional error below $.00021$, so the same
two leaf checks apply. Either choice gives
$G=0$. No uncommitted experiment can erase a
record.

Before any outcome, compute the available and
protected projections on the paid forecast gradient.
Both rows give $\Pi=0$ and $\kappa=0$. With only the
stable row, $\kappa>.98$ at both input probabilities.
For $C$ use \eqref{d:vtag:43} with signed coefficient $2p-1$
of absolute value at least $.30$, and first
coefficient below $.0041$. For $X$ the absolute
second factor in \eqref{d:vtag:44} is bounded away from zero because
the two sums differ only by a work contribution at
most $r u/(W_X+2)<u/4$. Thus
$(1-p)A_{\rm old}-pA_{\rm opp}\ge(.30-.35/4)u$,
whereas $R'/R<.0012$. For example, normalise the $C$ components by $u\Delta/A$ and the $X$ components by $Ru$. Allow absolute error $.001$ in each normalised component, including truncation. In $C$ the absolute ratio is at most $.0051/[.30(.25-.0041)-.001]$, and in $X$ it is at most $.0034/[.139(.30-.35/4)-.001]$. Both ratios are below $.14$, sufficient for $\kappa>.98$. Under \hyperref[d:release:eligibility]{the release-assay eligibility rule}, with no other trigger,
a threat releases resources for an evidence
episode only on an active conflicting segment.
At a live setup, the two registries give the following release-operation counts $G$
as a function of reversal probability $p$ and compatibility fraction $\kappa$.
\begin{equation}\label{d:vtag:63}
\begin{array}{c|cc}
 &\kappa>.98&\kappa=0\\ \hline
 p=.005&G=0&G=0\\
 p=.35&G=0&G>0 .
\end{array}
\end{equation}
The count includes operations performed even when the attempt fails. It measures the response of the allocation rule to threat and conflict. No assumption about subjective experience enters the calculation. The extra work can also be measured by the ordinary observations it displaces.
Use the same finite scratch bank and processor
for the coupon queue and comparison arithmetic.
A scheduled release block occupies one extra
signed sum of $\lceil\log_2(2n+1)\rceil$ bits,
its count and its precision checks, and displaces
at least one regular surveillance read from that
slot. When release is inadmissible, the registers
are free and the read can proceed. Include that
ordinary read, or its balancing load, in the
reserved maximum and prevent its result from
entering the current commitment by the same
strobe. The counter and scratch occupancy then
measure the extra global allocation, even on a
failed block. This comparison does not imply that
compatibility alone determines
effort for an arbitrary controller.
\end{proof}
\par\Needspace{5\baselineskip}
\begin{prop}[Resource volatility at the exchange boundary]\label{loc:physics-machines-4563}\label{d:rV84}
Let a passive input process visit the mode-zero
allocation of \eqref{d:vtag:37} with conditional probability at
least $p_0>0$ per reached period. The low member
has a deficit $r$ in that allocation, even with
perfect prediction, whenever past surplus is
exported at close and no other work channel
reaches it. If the two members take turns receiving the higher allocation, each faces this shortfall whenever it is the low member in mode zero. In isolation the probability of joint
continuation for $m$ periods is at most
$(1-p_0)^m$. For the fair stationary intervention
the paid coupled probability is at least $.91^m$
on covered ready states. More generally, isolation prevents service through any deadline at which cumulative indispensable demand exceeds initial usable work plus net receipts. A strict advantage for coupling also requires a sufficiently large probability of funded service on the same input law.
\end{prop}

\begin{proof}\label{loc:physics-machines-4582}
Sum \eqref{d:vtag:49} over the low member through each required
maintenance deadline. In isolation there can be no
continuation on a path where cumulative indispensable
debits exceed initial usable work plus admitted inputs
less intervening exports. This holds even if prediction
and all optional work are free. The first claim follows
by conditioning successively on the past. In \eqref{d:vtag:37}
the high member has $3r+B-C\ge3r$ before transfer.
It can pay $2r$ to fill the gap of $r$ and still meet its own demand. Deleting only the
transfer channel leaves the passive draws unchanged.
The fair-draw coupled lower bound follows from \eqref{d:vtag:50}.
Under the same input law the bounds separate strictly for $m\ge1$ and $p_0>.09$, in particular for the fair intervention.
This gap persists under the strict probability
inequalities. With the deterministic alternating
inputs of the earlier complementary-work proposition,
the sharper pathwise conclusion there applies.
\end{proof}

\noindent\textit{Individual continuity and loss of function.} 
For a fixed boundary, material trace, admissible
input family and time resolution, mark the currently
operative indispensable sets by the deletion test
in Section~\ref{d:V:sec:cut}. Record separately whether
their production or maintenance has an internal
causal parent on the trace. For suspended states, remove all external
replacement edges while preserving
the trace and compute the kernel
of first return to the active states. In a finite rate
graph, positive return within a declared interval
is equivalent to a supported internal path fitting
the deterministic delays with positive remaining
time for the required random jumps. Necessity follows
by decomposing a realised successful trajectory.

Sufficiency follows by assigning successive jumps
disjoint open intervals and multiplying the strictly
positive holding and jump probabilities. Deterministic
events alone at an allowed closed deadline are
checked directly. Irreversible loss requires the absence of such a path
at \emph{every} admissible restart time. Failure to
observe a return over a short interval is insufficient. The actual
probability by a specified deadline remains the
killed hitting mass. A vanishingly rare path does
not certify a useful performance bound.

In the model, birth occurs when the individual first establishes this operative, self-produced organisation.
Subsequent continuity requires the same retained
material boundary and a causal chain of operation
or internally restartable organisation through
each suspension. A functioning individual can lose the ability to replace a part before it ceases operation. Deterioration can be reversible. Death requires both cessation of operation and loss of the retained path to restart. The path test applies to the specified models. Identifying a biological individual and establishing its living status still require independent empirical evidence.

For a protocell, an internal route to rebuilding its essential membrane and metabolic constraints provides positive evidence under this test. Mere external replenishment does not
supply that route. A spore with an intrinsic restart
path passes the suspension test even with zero
current metabolism. Sterility changes neither test.
An isolated virion lacks an internal path if every
route to rebuilding it requires host machinery.
Treating the host and virus together changes the focal
individual. A bare autocatalytic set may satisfy
the endogenous production test while lacking an
individuating boundary. A flame sustained only by an external
flow lacks the internally retained
and renewed boundary required here.
An artificial system can satisfy these tests if its
own machinery maintains the boundary and its indispensable mechanisms using the available work. These conclusions depend on the specified interventions and system boundary.

Does the protected information in VCM identify the
material individual? Consider a successful reversal
in Theorem~\ref{d:V:thm:joint-return}, with the return
law in \eqref{d:vtag:50}. The wall and causal lineage
persist while the protected covariance loses a dimension
and the protected route and anchor change.
Conversely, two independently built regions
can carry identical digital records, snapshots
and traces after identical finite observation
strings. Their walls and constructor ancestries
are disjoint. Thus equality of protected information
is neither necessary nor sufficient for numerical
identity of the material individual. It remains a
measurable description of adaptive continuity.

\subsection{When the sensor draws power from the measured store}

An inaccurate reading on a display may leave the work store unchanged. In this implementation of VCM, the gate and the protected record draw power from the very store the sensor measures. We ask which interventions on the reading then have a physical cost.

\begin{definition}[A sensor that shares the work store]\label{loc:physics-machines-4678}\label{d:def:sensor}
Let the finite physical store have state
$w\in\{0,\ldots,W\}$ and fixed transducer scale
$C>0$. Its sensed voltage is the same
physical node variable $m=w/C$ that powers
the decision gate and parameter-write
circuit. The scale converts work packets to a reading. The charge--voltage law of a bare capacitor would require a separate energy calibration. The gate can operate only when
$w\ge w_{\min}$. A permitted local physical
intervention can (i) inject energy into
that node, increasing $w$ by an accounted
amount, (ii) shunt energy from it, decreasing
$w$ by an accounted amount, or (iii) sever
the node, which disables the gate. There is
no independently writable software copy of
$m$ in the control path. Sensing, inference,
memory retention, and parameter writes are
enabled only while their actual work debits
are payable from this store.
\end{definition}

\begin{prop}[Why a higher reading requires work]\label{loc:physics-machines-4698}\label{d:rV85}
Within the shared-node circuit, no permitted
intervention can make the powered gate read
$m'>m$ while leaving the true store at $w$.
An intervention that raises the reading by
$\Delta m>0$ must supply real work
of net amount $C\Delta m$ to the store. A shunt lowers the stock. Severing the connection disables the gate.

Consider the repair experiment starting one damage increment below absorption, with positive damage and repair rates $\lambda$ and $\mu$ and one packet left. At least one damage increment can be removed initially. A repair spends one unit to remove one increment whenever both are available. No other action uses the packet. With these two independent clocks alone, a one-packet shunt strictly lowers survival to every $t>0$. The strict comparison persists under a common independent Poisson supply of unit packets at any finite rate, with the same capacity and immediate acceptance up to the cap.
\end{prop}
\begin{proof}\label{loc:physics-machines-4708}
The first assertion is the state identity
$m=w/C$. The circuit has no transition
that changes $m$ without changing $w$,
and gate power is drawn from the same
node. Supplying voltage to the node is
an actual energy input and is included
in the pathwise work balance \eqref{d:vtag:2}.
Without further supply, the shunted system survives precisely when there is no damage by $t$, with probability $e^{-\lambda t}$. The unshunted system can also survive one damage event if a repair occurred earlier. Two damage events are fatal even after one repair. The resulting gain is exactly
\[
 e^{-\lambda t}\lambda\int_0^t(1-e^{-\mu s})\,ds>0 .
\]
Here the density of a single damage at $s$ and no other damage through $t$ is $\lambda e^{-\lambda t}$.

With supply, couple the damage, potential repair and input clocks. Write $R$ for the number of completed repairs and $w$ for remaining work. Until the first failure, the unshunted system dominates the shunted one in both $R$ and $R+w$. Indeed, a repair preserves the second coordinate. At equal $R$ the two damage levels agree and the unshunted store is at least as large, so the shunted system cannot be the only one to perform a repair. At unequal $R$ a single repair can at most close the gap from below. An arrival sends the second coordinate to $\min(R+W,R+w+1)$ for capacity $W$, preserving the order. The damage level is initial damage plus common damage arrivals minus $R$, so the unshunted system cannot fail first. At input rate $\nu$, paths with no input already give at least $e^{-\nu t}$ times the displayed strict gain. If the repair actuator draws through the gate, permanent severing precludes repair even after input. The comparison uses the specified repair dynamics. An intervention that also changes the clocks or other uses of work requires its own continuation calculation.
\end{proof}

This construction gives a physical test of the sensor used by VCM.
Alter the sensing path and measure both the gate response
and the trajectories of work and damage.
Proposition~\ref{d:rV85} rules out a falsely high reading
at fixed stock while the gate is powered in this circuit.
It also establishes a strict survival cost for the specified shunt.
Extending either conclusion to arbitrary sensor architectures,
attack channels, horizons or policies would require further
assumptions about the sensor and its power supply.

\begin{prop}[Readout interventions during operation]\label{loc:physics-machines-4738}\label{d:rV86}
\label{d:V:prop:readout}
Fix a finite operating horizon $N$ in \eqref{d:vtag:50} before choosing the tolerances and rates. Power the write gate, finite memory refresh and precision selection of \eqref{d:vtag:49} from the measured node. An unrefreshed bank is unavailable after its fixed deadline. When acquisition is credited, the specified reserve pays for all refreshes. Use the single reading, isolated pulse and fallback rules below. Start in the covered class before the fresh fair draw. A causal alteration of the allocation or terminal report, with no added information or work, cannot improve the probability of service throughout those $N$ demands. The inequality is strict if it causes a different executable decision with positive probability on a live branch.
\end{prop}
\begin{proof}\label{loc:physics-machines-4742}
Compare at the same initial stock, physical opportunity and deadlines. At allocation and at the terminal choice, the intervention may randomise the report sent to the foreground selector conditional on its full paid history, including the original bit. It cannot change the hidden reaction, protected record or actuator law, or expose a second test. Before commitment the selector cannot read the timing, disposal flag, unfinished state or either member's individual store level. In the exchanging pair the prefix debit from the high store is fixed before the routing draw. A gate failure before the draw invokes the actual fallback. An unaffordable requested transfer fails under \eqref{d:vtag:37} with no second draw. A catalytic pulse is either suppressed or issued intact through the same contact. An empty socket keeps the incumbent. No pulse can be tailored to the internal strain. Insufficient charge, a shunt or a disconnection may force another available command or remove probability mass from the transition law of an issued command. With a fixed command they cannot change the law of surviving successors except by such deletion. This last comparison uses the isolated drive, fixed padded debit, prescribed refill or export and the same inlet at the next demand. If a changed residual affects the next decision, keep it as a different outcome or command and check the bounds below for it. A general intervention that rewires the apparatus has no such guarantee.

Charge every attempt, including a failed preparation. Keep the actual successor following service even if it is obstructed, and give death no successor. We use two scores on the same histories. The lower score counts completed matched returns to the covered class $\mathcal E$ of Theorem~\ref{d:V:thm:joint-return}. The upper score counts every service, even without cleanup or re-admission. At each subsequent demand a disabled state must still serve the same independent fair challenge by its specified direct fallback. It obtains no new test. Merely removing obstruction paths from a service calculation would invalidate this comparison.

Write $q_C=R_{50}R_5$, $q_X=.95(1-e^{-10})$ and let $q$ denote the appropriate factor. Choose $0<e\le10^{-7}$ so that
\begin{equation}\label{phys:tube}
 (q+e)^j<1.0001(q-2e)^j\qquad(0\le j\le N)
\end{equation}
in both devices. Such a choice exists by continuity at zero because the list is finite. Make the matched race probability lie in $[q-e,q]$ and the remaining incident mass at most $e$ conditional on either draw at every covered start. To achieve this, apply the finite slot construction with this smaller allowance to failed starts, switches, missed high reports, false positive releases, unavailable sockets on the high line, lost seating, rejected fits, writes and failure to restore readiness. Leave the scored races themselves unchanged. The low-input filled-socket probability remains in $(.00035,.00045)$. It need not be reduced with $e$, since a filled socket on a stay does not force a pulse. The fair relative bit is drawn afresh. With $e$ fixed, choose the comparison counts first, the work scale and exposure clocks next and the positive switch rate last. This is a separate finite design for the prescribed horizon.

Fix a covered history. For relative input $b$ let $L_b(y)$ be the live issuance event for the original bit $y$ on the potential clocks, with probability measure $\nu_b$. The mass reaching $y$ is $D_y/2$, where $D_y=\sum_b\nu_b(L_b(y))$. For each executable command $a$ let $S_b(a,x)$ be its service event ending in recorded successor $x$. Its true conditional row is
\[
 P_y^a(x)=D_y^{-1}\sum_{b=0}^1\nu_b(L_b(y)\cap S_b(a,x)).
\]
For continuous records use the same formula on measurable sets. Failures before the bit lose their original mass. An incomplete live attempt is included in silence. Intersecting events on the same clocks preserves any dependence between failure of a socket request and the report. In particular $1-e\le D_y\le1+e$. With truthful command $a_y$, the matched race on draw $y$ outside incidents issues this bit and reaches $\mathcal E$. Thus $D_y P_y^{a_y}(\mathcal E)\ge q-2e$. Conversely, on either draw, every service under truthful reporting requires the best race or an incident, so the complete truthful service row has mass at most $q+e$.

We compare $a=P_y^{a_y}(\mathcal E)$ with $b'=P_y^{a'}(\text{all})$ for each genuinely different executable command $a'$. A wrong detent on the consistent draw requires the inferior race, bounded by $.737$ in $C$ or $.05$ in $X$. Failure to replace when the opposite tip is required needs cold service with probability at most $.001$. In each case add $2e$ before division by $D_y$ for incidents and inconsistent reports. These bounds give $a>b'+.00022$. The closest competitor is a pulse at the old detent after a silent report. Couple it to the matched race on the consistent stay. In the product construction the low-input occupied contact and potential matched race are independent before deleting incidents. Their intersection has probability at least $.00035(q-e)$. On a clean occupied contact the prescribed pulse moves the spare and its cold race retains at most $.001$ of the matched probability there. Credit the pulse with every matched success on all other contacts, including refusals. The branch outside the consistent report and losses from the clean projection can cost at most $4e$ in the difference of the two unnormalised scores. Hence
\[
 a-b'\ \ge\
 \frac{.00035(q-e)(1-.001)-4e}{1+e}>.00022
 \quad\text{in }C.
\]
Here the mismatch and loss races can be coupled by independent thinning of the matched race, since the two acceptance ratios are no larger than one. This construction couples potential outcomes for comparison. It does not expose a failed attempt to a second selection.

At allocation, a distinct choice includes its whole remaining program and every possible subsequent manipulation. Direct control with an input-independent serving identity has ceiling $.51$ by the fair draw, the cold factor and the switch allowance. The extra terminal assay is charged on every branch and gives at most $.86(.819)+.001<.706$ in $C$, and $.86$ in $X$, as in \eqref{d:vtag:60}. These bounds use the independent port and the subsequent compulsory service ceiling, even with perfect information thereafter. Either bound is less than $q-2e-.00022$. An unready direct state has no diagnostic option and obeys the direct bound. At each choice point, loss of a branch gives zero continuation. Invoking fallback gives the actual fallback row.

For $j$ remaining demands let $V_j$ be truthful service probability. Multiplying these positive rows and applying induction gives
\[
 (q-2e)^j\one_{\mathcal E}(x)\le V_j(x)\le(q+e)^j
\]
at every retained start. At a covered decision with $j$ demands after the current one, the truthful value is at least $a(q-2e)^j$, whereas a changed action followed by truthful play has value at most $b'(q+e)^j$. Inequality~\eqref{phys:tube}, $0\le b'\le1$ and the gap $.00022$ make the latter strictly smaller. The same calculation uses the complete program rows at allocation. Backward induction first at terminal choice and then at allocation bounds arbitrary later corruptions by truthful continuation. More explicitly, at a history $h$ reached by the process, let $v_h(b)$ include the true successor values, $b_h$ be the original decision and $K(b\mid h)$ the induced choice distribution. Conditioning gives the loss bound
\begin{equation}\label{d:vtag:64}
 \E[S_{\rm truthful}-S_{\rm changed}]
 \ \ge\ \E\sum_b K(b\mid h)\{v_h(b_h)-v_h(b)\}\ \ge0 .
\end{equation}
If the process reaches a decision with probability less than one, multiply its conditional contribution by that probability. Equivalently, telescope the value differences along the altered play, taking zero after death. A different choice on a set of positive live mass makes the inequality strict. Altering the display can leave the value unchanged if the action and all binding guards remain the same.
\end{proof}

Comparing only the probabilities of immediate survival can reverse the ranking. Suppose a truthful transition has mass $.795$ to its own state. Another action has mass $.79475$ there and $.000003$ to a state with survival factor $.819$. Although its first-step mass is lower, after 200 further repetitions the difference divided by $.795^{200}$ is $.000003(.819/.795)^{200}-.00025>0$. For instance, the binomial expansion through term five already gives a lower bound above $84$. The finite-horizon control of successor values in \eqref{phys:tube} avoids this error.

A change in the charge at a shared node and a change to information alone are experimentally separable. For the latter, keep the energy history matched and compare the distributions of available observations and actions. Interventions on correlations have been used to measure changes in viability \citep{orgSemantic}. Here the observable score can include both an uninterrupted-service flag and a funded return. Falling below the refresh and gate minima disables the protected transaction independently of the display. Adding power or an independently writable signal would change the experiment.

\subsection{Proof of the joint formation and recovery result}
\label{d:V:sec:conjunction}

The proof now combines formation, observation and recovery. Each factor is conditional on the state actually reached. In particular, the controller that first observes a reversal still has the old setting and must pay for its correction.
\begin{proof}[Proof of Theorem~\ref{d:V:thm:integrated}]\label{loc:physics-machines-4790}
Work on the product of the preassigned input, arrival,
loss, test and private random clocks. Give the controller
the increasing history of paid receipts and reports.
Keep the internal registers of unfinished instruments
in the physical state. The conditional experiments in
Lemma~\ref{d:V:lem:block} use this history. To project onto the decision
history, sum the marked kernels
over internal states, including all failed preparation
states. The full evolution is specified by the guarded
jumps and the paid instruction transitions of \eqref{d:vtag:1},
\eqref{d:vtag:37}, \eqref{d:vtag:42} and \eqref{d:vtag:49}. Hitting kernels apply at the
announced deadlines by adjoining the clock phases.

To make the same choices in both
domains, fix the library containing the direct option, measured block and
terminal-test alternative of Theorem~\ref{d:V:thm:substitution}
before dividing the error budget. Use the same
enumeration, eligibility, precision, projector,
erasure and allocation rules in both domains.
Reserve all forced arms, clock readings and
intervention cells of Section~\ref{d:V:sec:intervention}
at acquisition. The observed raw alphabets, physical
guards and returned values alone distinguish the two
interfaces. Use one conservative maximum for every
count, one minimum for every positive tolerance, and
the larger word and slot arrays in both. All numerical
tests are against the corresponding measured quantities.
A useful joint choice is to run \eqref{d:vtag:48} with target
$\eta' <\min(\eta/2,.001)$ in each domain, use
$z_A<.001$ and choose $l$ with $(1-.49)^l<.001$.
The union bound over both domains is less than $\eta$,
and the commissioning bound of Lemma~\ref{d:V:lem:funded}
exceeds $.995$ on either working geometry.
The commissioning bound includes failed acquisition attempts. The operating bounds separately include failures of subsequent assays.

The extra terminal-test slots and port price in \eqref{d:vtag:60}
are fixed before $T$ and the work caps. The test
count uses the conservative $.75$ gap and the
conditional live signal, independent of the additional
port survival. Choose the shorter read time and
longer test exposure with the strict ratio in \eqref{d:vtag:60}.
The reserve may fund both trials, but only the
selected one executes. For the work inequality \eqref{d:vtag:61}
one can let the extra packet charge grow as
$\lfloor\sqrt K\rfloor$ at the choice of $K$ in
Lemma~\ref{d:V:lem:funded}. It dominates the fixed
reading and word costs and is $o(K)$.

For the growing
material family, charge the real work of
the extra copies as well. Choose the action horizons,
exposure and counting tolerances in the order of
that lemma, then the initialisation counts, caps,
clock rates and finally the extra jump intensity.
The new terminal-trial program has lower value
even under its optimistic bound. Adding it to the library therefore
leaves the selected program unchanged. In
particular the exposure in \eqref{d:vtag:60} is never multiplied
into the short model route a second time.

Theorem~\ref{d:V:thm:step} verifies each AFM and physical
gate at the resulting information states.
Theorem~\ref{d:V:thm:joint-return} compares the complete
programs and supplies the uniform tagged rows.
For the locked policy with the same resources, survival
bounds the probability of a funded return on each row. Its fair-input
bounds are $.779$ and $.501$. Conditional on a reversal they are at most $.738$ and $.051$, including the $.001$ switch allowance. After accounting for commissioning,
the bounds still give
$.995(.794)>.779$ and $.995(.928)>.501$.
For repeated returns, retain the matched paths of Theorem~\ref{d:V:thm:joint-return}. At each prescribed draw they send at least $l_i$ of the probability from every covered start back into the covered class by the same deadline. Thus \eqref{d:vtag:50} applies at every finite length. Commissioning is paid once.
Equation~\eqref{d:vtag:61} uses the same rows and the same
once-only acquisition event. The interventions
\eqref{d:vtag:62}--\eqref{d:vtag:64} change inputs or wiring at fixed
control rules. They supply the threat and resource
comparisons without changing the prior in \eqref{d:vtag:50}.

Finally, Theorem~\ref{d:V:thm:formation}
gives both necessary support counts and sufficient paid
formation histories. Theorem~\ref{d:V:thm:physical-product}
embeds those histories into the catalytic process
before its first predictor sample. Its stock, work,
clock and encoding scalings allow the preceding
finite choices for each $L$, and \eqref{d:vtag:59} already includes
the common environmental draw. The strict choices
persist for sufficiently small perturbations within the stated
physical families. This openness result holds with the
structural identities, wiring and integer
capacities fixed, completing the proof.
\end{proof}

\section{Mechanical calibration and interruption}\label{d:block:12}
The bearing isolates the effect of interrupting the last operation that carries information about the load. A moving contact carries a calibration across a gap. The bearing can complete one stroke even after losing the path needed to calibrate the next one. This distinction allows us to compare the service probabilities of three mechanisms without assuming a common energy per stroke.

\subsection{A bearing assembled from local contacts}\label{d:G:sec:medium}

We specify an idealised driven mechanical medium. Its primitive laws include bistable matter, polarised forces, exclusion, a pressure boundary and a pulsed environment. We assume no processor, table of correct decisions, path of conducting grains or knowledge of the sign to be chosen. This example lets us test the interruption bound under local rules that differ from both catalysis at a word tip and work exchange between two stores.

\subsubsection{Local laws for all configurations}

\noindent\textit{Geometry and deposition.} 
Take $n$ independently fed patches. Each has a passive pressure aperture, a channel carrying solid material towards it and a bounded porous collar with at most $m$ sites and bounded local degree $\Delta$. Let $o$ be the site at the aperture and $i$ the site facing the outer stream. The possible contact graph between them is an arbitrary finite piece of the porous medium with endpoint distance at least $d$, where $d\ge2$. With probability at least $c_g>0$ the distance is $d$ and a separate compression recess $z_0$ is accessible next to the aperture. The recess is off the contact graph, behind a mechanical baffle. Geometry can be deterministic or sampled independently of deposition. For instance, use an insulating gap and a perforated rectangular lattice around it, deleting some sites independently. The shortest possible path through the lattice has $d$ bonds. The drive has no role in selecting paths.

A wash leaves at most one rough magnetoelastic grain per site. With incoming intensity $x$ and independent adhesion $a_j\in[a_-,a_+]$, $0<a_-\le a_+\le1$, the probability of retention is $1-e^{-a_j x}$. Equivalently, expose a free site to a successful adsorption clock of rate $a_j$ for time $x$ in normalised units. A finite alternative has just one admission with probability $1-e^{-x}$ and retention $a_j$, giving $a_j(1-e^{-x})$. Either law can be used throughout. For bounded $0<x\le x_0$ the independent probabilities lie between $c x$ and $C x$, with absence bounded below by a positive constant. Use the single-admission law for a hard input budget. No later pulse deposits grains.

All grains have the same rules. A rough contact can hold a mobile solid at an opposed stop. The stop position determines whether pressure, the moving stream, or a side flow can act on it. Neighbouring collar grains can form a bridge in a finite wet interval, with probability $1-e^{-\lambda_b t_b}$ independently on each possible edge. No bridge forms on an empty support. The baffle transmits scalar work by compression but has no magnetic contact. The grain at the aperture can convert normal motion to work against the load. Without it the stream washes through. Unused solids are vented as waste. The only other route from the outer stream to the aperture transports a body with its angular coordinate randomised and its weak strain quenched. It cannot deliver a torque or an earlier readout to the orienting jaw. Mechanical work flows outward through a check valve. A pressure change there cannot return a signal before seating. These directional, timing and shielding conditions are independently testable restrictions on the geometry.

\noindent\textit{Mobile material, support and drive.} 
Two successive layers from the mobile stream attach at a projecting edge under compression. Each addition uses one work packet and one layer. The first forms a polar surface and the second stiffens it, with independent positive attachment clocks and fixed shutters. An incomplete solid cannot bear a load. Uniform compression can initiate attachment at a wet rough stop. Thereafter the starter face is a protruding edge of a seated laminate. Its motion extrudes the next two layers into the adjacent one-way stream. Washing the edge away prevents this addition. A single fixed-length conveyor carries the loose laminate through the outer contact and back along the quenched channel. The conveyor has a finite number of slots and requires finite traction work and travel time. A bounded chain of adjacent passive cells with one paid displacement per cell realises this convention. No multi-site jump is needed. Exclusion at the starting edge limits each feed to one laminate.

At the aperture a pressurised seated laminate holds the seal during one grace interval. One service stroke wears its load surface smooth. The remaining rim holds pressure during the next grace interval and powers the starter, but cannot deliver another service stroke. An open aperture vents before a new feed can arrive. At a closed aperture a concerted sliding displacement seats a new laminate while ejecting the old one. A hard pawl then fixes one of two mutually exclusive faces $a=\pm1$ until after the demand. The applied angular impulse from the local grain selects the face. With no transmitted impulse a constant preload selects the positive face. The preload may also be set by any funded alternative controller in comparisons. No such controller can reduce the cost or duration of the common seating schedule. There is no second body or second attempt before the draw.

In each period a fresh field $E$ takes either sign with equal probability conditional on the paid history. Local attachment can give the mobile laminate a fixed, inaccessible polar orientation $\tau=\pm1$ relative to its edge, drawn independently of $E$. Define the effective sign $e=\tau E$. Before seating, the only unquenched interaction with $e$ is a weak torque at a temporarily opposed surface. Strong coupling is screened until the pawl closes. The two faces drive opposite ratchet channels. At the aperture let the effective driving work be $W_0+Jae$, $J>0$. With base rate $k_0$ and sensitivity $\gamma$ to the work term $Jae$, the slip clock has rate
\[
 k(a,e)=k_0 e^{\gamma Jae}.
\]
It competes with a dissipation clock of rate $\ell_0$ until the shutter closes at $t_h$. Write $f(k,b,t)=\int_0^t k e^{-(k+b)s}\,ds$ for the probability that the rate-$k$ clock wins by $t$ in \eqref{d:vtag:6b}. The service probabilities are $h=f(k_0e^{\gamma J},\ell_0,t_h)$ and $l=f(k_0e^{-\gamma J},\ell_0,t_h)$. Both slip energies suffice for the same useful stroke, with the surplus dissipated. The activated-rate model is an assumption specific to this mechanism.

\noindent\textit{Outer arrest and weak torque.} 
An opposed rough stop at the stream arrests the loose solid if a contact clock fires before the transit cutoff, with probability $u=1-e^{-\lambda_u t_u}$. Otherwise the solid passes directly to seating at the common tick. When the solid is arrested, a single strained pellet can open a weak contact for it. A pellet has a single discharge. The torque competes in two directions with rates $\alpha\exp(\pm \sigma e J_s)$ for the $+$ and $-$ directions. Here $J_s>0$ is dimensionless and $\sigma\in\{-1,1\}$ is an independent mounting orientation fixed for that patch. Only the local grain experiences the torque. Thus, conditional on a registered impulse,
\begin{equation}
 Y=\sigma e\,\xi,\qquad
 \Pp(\xi=1)=p_s=\frac{1}{1+e^{-2J_s}}.                               \label{d:G:eq:read}
\end{equation}
This follows by dividing the rates by their sum. The total rate and timing are independent of sign. The same surface and field determine $k$ at service. Without a laminate there is no torque. A failed excitation can jam the arrested body and miss the deadline. The no-pellet path leaves the weak contact closed and the passage open. Waiving a trial saves its debit and avoids its jam risk. Both cases use the same timetable.

\noindent\textit{Bonds and local propagation.} 
An occupied site carries a transient two-state domain. During the wet-to-dry transition each joined pair of grains with instantaneous signs $s_j,s_k$ can freeze a contact of either polarity $b_{jk}=\pm1$. The energy term is $-J_b b_{jk}s_js_k$. A local competition with rates proportional to $\exp(\pm J'_b s_js_k)$ gives $b_{jk}=s_js_k$ with probability $p_b=(1+e^{-2J'_b})^{-1}$ conditional on locking. Conditional on the spins, use independent clock pairs on distinct bonds. The probability of locking by the shutter deadline is positive and independent of the signs. It enters the bridge probability. Unlocked contacts do not conduct. There is one consumable contact unit per bond. All contacts obey the same law, including those on dead-end branches. A frozen contact is held by a hard barrier above all later wash and actuation work per contact. Below that barrier a later pulse changes transient domains but cannot write a contact. An irreversible heat export and quench reset the domains.
A perfectly fixed contact is an ideal retention law. With an independent spontaneous release rate $\eta>0$, the probability of no release by $t$ is $e^{-\eta t}$. A prescribed loss tolerance $\delta\in(0,1)$ thus requires $\eta\le-\log(1-\delta)/t$ for this no-release event. A fixed positive hazard cannot be omitted from a long-run transition kernel.

During a powered pulse a sign $s$ at one end of an occupied bridge lowers the energy for the neighbour sign $b_{jk}s$ by a fixed amount. In a hard-threshold interval only this alignment can propagate. A paid packet activates at most once per grain, with a positive exponential clock along each enabled bridge. First arrival fixes the domain until the common quench. Equal-time ties have probability zero. The propagation time cutoff is fixed. If the signal fails to arrive on a powered route, an unretracted pin causes a jam. A different geometry can instead permit a blind fallback.

For the quantitative family, use a pin that stays engaged until the aperture receives the completion impulse, with a failed release charged as a miss. A pin that was never raised imposes no such cost. On timeout with the pin raised, the common wash quenches the attempted trial and ejects the jammed solid without seating it. The old rim still holds until the grace deadline. The missed compulsory stroke then counts as failure. The pin return, washing and elapsed grace time are charged. Small sign-independent transmission errors can also be represented by independent binary reversals on traversed edges. A sign-dependent travel time would require including it in the observations.

\noindent\textit{Initial contact.} 
During initial compression the first laminate has a fair random seating orientation $r_0$ from isotropic motion, independent of the drive. The aperture grain holds that angular sign until drying. If arrested, the same initial laminate touches the upstream grain before its first compulsory stroke. The open low-pressure phase supplies the weak exposure by work from the initial compression. Its local domain holds $Y_0$ through drying. The first face is fixed by the initial orientation. The first compression and wet imprint are common physical initialisation, before any optional control. The separate wet shutters can have longer duration than the later dry schedule, so their completion probability can differ from the dry operating probability $g$ defined below.

Intermediate domains carry arbitrary local spins, for example independent fair signs. Drying locks the adjacent products while the two endpoint signs persist. This can occur after seating while the outer domain still retains its exposure. If the calibration contact was absent, its domain has its ordinary random value. There is no supervisory connection from the true sign. The controller receives no label for an orientation, a correct trial or a good bond.

\noindent\textit{Service power and restoration.} 
Before each demand the reserve $B$ covers the finite common preparation and the holding leak but is below the compulsory draw $D$. A successful stroke delivers $I$. If $A$ bounds all other debits in that interval, including compression work, take
\begin{equation}
 A<B<D,\qquad I>D+A .                                                 \label{d:G:eq:impulse}
\end{equation}
Overflow drains to $B$ after the draw. A successful stroke starting with the common reserve thus funds the next reserve. This inequality reserves the maximum cost of producing a pellet, whether or not a precursor arrives. Without a successful stroke the draw fails. The strained pellet is a separate material stock and cannot be synthesised from work alone. Initially a wet film at the outer rough contact can trap one mobile precursor, compressed by the first stroke, with probability $\gamma_0>0$. The wet film is consumed. In later periods a transverse supply passes through the side recess.

A rough grain there retains one precursor on a local capture clock before cutoff, with probability $q=1-e^{-\lambda_q t_q}$. Without the grain the precursor exits. Normal motion of the newly seated, operating laminate alone compresses the trapped precursor and drives the pellet out through the one-way feed to the slot. Spent casings travel to waste. At most one pellet is produced per period. The mechanical catcher has a single retaining pocket in the basic medium. With additional passive pockets, any excess spills after delivery. The geometry excludes storage of free feed between pulses. Pressurised torque tests need an intact strained pellet. The open-film startup cannot be repeated under pressure.

\noindent\textit{Origin of the orienting mechanism.} 
The pawl can be realised without a sign-reading instruction at the aperture. A terminal grain has the same two remanent directions as any interior grain. The unlatched edge has two oblique contact faces. At a local compression plate a constant preload supplies a positive lateral impulse $P$. A freshly magnetised projecting grain adds lateral impulse $Ts_o'$ with $s_o'\in\{-1,1\}$, and a quenched domain adds zero. A face catches if the impulse in its direction exceeds the dry yield $Y_c$. Choose $0<Y_c<P<T-Y_c$. Then with no signal the positive face catches. With either nonzero domain its indicated face alone catches. Compression next raises the cross-face yield above $P+T$ before the strong field is exposed.

With no grain there is no opposing edge for either face to bear pressure. The same contact potential $-J_b b_{jk}s_js_k$ gives a local aligning bias at a terminal face with fixed surface polarity in place of its neighbour. The impulse and irreversible closure consume part of the assembly work. The free plate, its two faces, transient magnetic states and rough supports obey local laws. Their coupled action requires occupied neighbours and a working pressure source. No comparison table or connected relay is present in empty geometry.

\begin{figure}[htbp]
\centering
\includegraphics[width=1\linewidth]{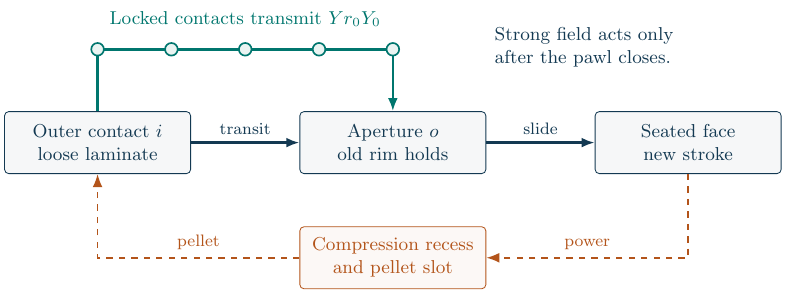}
\caption{Four locked bonds transmit the calibration between the outer contact and the aperture. The lower dashed path carries the resources for a later test. The strong field acts only after the pawl closes.}\label{d:G:fig:contacts}
\end{figure}

Only slab geometry, a finite sequence of sign-independent global pulses, local contacts and material properties have been supplied. Pressure, selectivity and the initial imprint are idealisations with explicit causal roles. A solvent that rewrites all polarities each period, a direct torque leak or a loose cartridge capable of delivering the compulsory stroke would change the physical system. Figure~\ref{d:G:fig:contacts} shows how the locked path transmits the orientation while a second path supplies the next trial.

\subsubsection{Calibration, transmission and service}

In this arrangement a moving plate arrested against a pellet compresses its loose retaining lip. If both are present, the pellet discharges on contact. An empty pocket or an unarrested plate cannot exert that force. In the comparison without a trial, a fixed bypass stop can hold the lip away from the plate on the same schedule. Thus the arrest and the presence of the pellet determine whether a trial occurs, without a separate control program. The torque-sensitive grain, the locked bridges, the transient domains and the two stable face orientations provide the only means of signal storage and selection during autonomous operation. The following calculation determines what each connected geometry does.

\begin{lem}[A contact path stores a calibration]\label{loc:physics-machines-4955}\label{d:rG9}\label{d:G:lem:imprint}
For any connected pair of occupied endpoints with correctly imprinted bonds, every transmitting path sends $Y$ to the aperture as $r_0Y_0Y$ when an initial contact occurred. On the event $r_0Y_0\sigma=1$, the decision has accuracy $p_s$ for the later effective sign. On the opposite event its accuracy is $1-p_s$. A paid first service, the first arrest and a correct imprint have positive joint probability. The apparatus does not learn which event occurred.
\end{lem}
\begin{proof}\label{loc:physics-machines-4958}
For any path $j_0=i,\ldots,j_k=o$, the product of the frozen bond signs is
\[
  \prod_{\nu=1}^k s_{j_{\nu-1}}s_{j_\nu}=s_i s_o=Y_0 r_0 .
\]
Each intermediate spin occurs twice. Therefore all first-arrival paths agree, without selecting or programming one. Use \eqref{d:G:eq:read} on the later laminate. The alignment event is independent of the later measurement errors. With initial accuracy $p_0>1/2$ conditional on a registered initial weak mark, as in \eqref{d:G:eq:read}, the masses of first compulsory service and correct or inverted terminal calibration, conditional on initial mark completion, seating and faithful bonding, are respectively
\begin{equation}
 c_+=\tfrac12\{h p_0+l(1-p_0)\},\qquad
 c_-=\tfrac12\{h(1-p_0)+l p_0\}.                                   \label{d:G:eq:cal}
\end{equation}
Indeed, the first randomly oriented face matches the required face with probability one half. When it matches, a correct weak sign produces alignment. When it mismatches, an erroneous weak sign does. The first terminal and weak races use fresh clocks on the same initial physical sign. Both masses include the appropriate probability of first service. Their sum is $(h+l)/2$, so an unfavourable startup has not been conditioned away.
\end{proof}

The memory here is a physical correlation between two observations, retained across domain erasure. For the comparison without a correlated record, choose the mounting orientation by a fair draw at installation and replace the startup mark $Y_0$ by an independent fair sign. The first service depends on the initial face and drive, and registration times carry no sign information. The two mounting orientations therefore remain equally likely given the remaining pretrial history. Averaging over them, a device with no correlated record and access only to $Y$ matches the first subsequent fresh sign with probability one half, regardless of the computation it performs. With the imprint and initial service the excess match probability on a registered later trial, for faithful bridges, is
\[
 \frac{(c_+-c_-)(p_s-1/2)}{c_++c_-}
 =\frac{(h-l)(2p_0-1)(p_s-1/2)}{h+l}>0 .
\]
It is lost on severing the transmitting path. The orientation $r_0$ alone does not calibrate $\sigma$. Randomly useful orientations can also occur in untrained patches. The intervention distinguishes acquired correlation from chance alignment. A single contact establishes the associative calibration without subsequent retraining.

\noindent\textit{Failure and stability.} 
If there are at most $m\Delta/2$ potential bonds, faithful imprint conditional on occupied locked edges has probability at least $p_b^{m\Delta/2}$. On an isolated path of $d$ links with traversal rate $\lambda$ and duration $t_m$, the completion probability is
\[
  L_d=1-e^{-\lambda t_m}\sum_{a=0}^{d-1}\frac{(\lambda t_m)^a}{a!}.
\]
It follows from the sum of $d$ independent exponential holding times. With independent transmission sign errors $\epsilon_j$, the accuracy $p_s$ becomes
$[1+(2p_s-1)\prod_j(1-2\epsilon_j)]/2$, as follows by multiplying the means of the noise signs. For branching, condition on the realised transmitting path when clocks are independent of sign. Additional defective bonds can produce disagreement. The faithful event alone gives a sufficient lower bound, with its probability charged once. Repeating an independent commissioning factor at each period would misrepresent a fixed contact. If frozen bonds instead fail permanently at a rate with survival $\chi<1$ per round, a working-to-broken transition is needed. The calibration is then temporary, so its steady transition row no longer applies. The finite-horizon lower bound for retaining the contacts over $r$ rounds then includes the factor $\chi^r$ for independent survival in each round.

\noindent\textit{Service with and without a trial.} 
Fix a physically aligned, isolated path with a working side pocket. Independent finite growth and motion clocks, seating and holding survival give a common probability $g$ of reaching terminal service after the ordinary operations. A premature failure uses its actual debits. At an opportunity, the additional factor $s$ for avoiding a jam is the product of the probabilities of receiving the weak signal before timeout, completing the path, releasing the pin and surviving any additional independent hazards. Conditional accuracy is $p$. Let $b$ and $v$ be the service probabilities for a direct choice and a trial, respectively. Averaging over the fresh signs gives
\begin{equation}
 b=g(h+l)/2,\qquad v=g s\{p h+(1-p)l\}.                               \label{d:G:eq:bv}
\end{equation}
Here $g$ is a scalar completion probability, distinct from the vector $g_e$ in the storage theorem. The direct value $b$ bounds every admissible choice without a trial because the upstream sign has no earlier path to the aperture. Without the impulse the orientation, however chosen from the past, has the same law on both signs. The seal forbids a second stroke, so $b$ is sharp. Grant a competitor full readout of the transmitted binary sign and even correct knowledge of the static calibration. Other live receipts are independent of the sign conditional on that bit in the isolated path with error-free propagation. The endpoint is the only decision port.

For a single bit of symmetric accuracy $p\ge1/2$, comparison of the two likelihoods shows that choosing the indicated face maximises the conditional probability of a match. The arrival and service factors give exactly $v$. With additional independent transmission noise the same conclusion uses only the actual final bit and no intermediate tap. Granting access to a cleaner interior bit would change the comparison. A second impulse is physically blocked by the single exposure and passage window. A direct choice without exposure retains all the savings from omitting the trial.

A blind bypass stop, a paid history-based orientation and the unrestricted powered clamp all face the same support, costs, input and loss law. Mechanical actuation implements the greedy policy autonomously. For a fixed realised calibration, the stock law is a one-mode process up to orientation symmetry. The unknown fixed calibration is not a public mode of the raw ensemble. We apply the mode reduction separately to obtain an upper bound for each fixed installation and a lower bound for the same autonomous mechanism on all installations. Only then do we average the actual kernels. The one-way compression feed gives an independent Bernoulli production flag conditional on successful service of the new laminate.

For an aligned installation with one pocket and $v\ge b$, taking the trial whenever available also maximises survival through any fixed number of further demands. Let $f_0,f_1$ be continuation values for the empty and full pocket, and set $M=(1-q)f_0+qf_1$. Initially both values are one. Suppose $0\le f_0\le f_1$ and $bf_1\le vf_0$. At an arrest with a full pocket the trial earns $vM\ge bf_1$, the bypass value. The updated pair is therefore $bM,(1-u)bf_1+uvM$. Its second entry lies between $bM$ and $vM$, preserving both inequalities. This induction uses the actual replenishment law after each successful discharge.

Preparation consumes no opportunity-dependent stock other than the stated pellet. On the common dry schedule, pellet release is the same irreversible operation that opens the weak contact. No pulse can be read first and paid for only when favourable. Equations \eqref{d:G:eq:bv} and \eqref{d:G:eq:two} therefore refer to the same hardware. The candidate itself supplies the mark before taking the indispensable role. Removing it at the outer stop leaves the funded incumbent seal intact throughout the grace interval. Removing the old seal vents the patch. After concerted seating only removal of the new one vents it. A correct opposite actuation changes the ratchet channel itself. Even if the impulse stored in the rear pellet remains, disabling compression of a new pellet after that stroke blocks later replacement of a consumed pellet. These interventions verify the protection, role reversal and production tests without a named readiness state.

\noindent\textit{Accounting for startup errors.} 
Let $H_0$ require the isolated path with faithful wet locks, an accessible recess occupied by a rough grain, initial seating, arrest and completion of the initial weak measurement. It does not specify the two signs or the first service outcome in \eqref{d:G:eq:cal}. Compute its probability by the independent local factors above. With a single pocket and no other startup supply, write $\nu_0=(1-\gamma_0,\gamma_0)$ for primer availability after that stroke. Let $K(w)$ be the one-period service kernel on pellet stock
(empty, full) in \eqref{d:G:eq:two}, with $w$ in place of $v$.
A stock row multiplied by $K(w)$ retains the mass of successful
service at each resulting stock. Use $w=v$ for aligned calibration
and $w=v_-$ for reversed calibration. On these histories the mass of first service and $r$ later services is exactly
\begin{equation}
 \Pp(H_0)\big\{c_+\nu_0 K(v)^r\one+c_-\nu_0 K(v_-)^r\one\big\},
 \qquad v_-=gs\{(1-p)h+p l\}.                                        \label{d:G:eq:mix}
\end{equation}
Use $\gamma_0$ for the total first-fill probability if simultaneous feeds are allowed. Under the basic schedule the transverse feed opens only after the first stroke. $K(v_-)$ evaluates the actual clamp, even if a more informed policy would decline the trial. The formula gives a lower bound on the total mass because other histories contribute nonnegative mass. For the corresponding event with an empty recess, use its own probability in place of $\Pp(H_0)$ and set $q=0$ in both service kernels. No decision is based on $H_0$ or on the unknown sign of calibration. For a direct versus powered comparison on \emph{both} startup signs, use the same $H_0$ and first service, and replace $v,v_-$ by $b$ in both terms for the direct rule. For one later period the gain is
\begin{equation}
 \Pp(H_0)u\gamma_0\{c_+(v-b)+c_-(v_--b)\}.                            \label{d:G:eq:startupgain}
\end{equation}
It is strictly positive when the bracket is positive. We give an unconditional comparison across geometries below.

\subsubsection{Formation probabilities, time and simultaneous feasibility}

Fix the following physical events within a finite number of periods. A response means a changed setting under paired opposite weak torques with the rest of the prefix fixed, measured at a live contact on the actual path. Use the same region for every required operation.
\begin{description}
\item[$B$] Initial pressure service, self-powered formation of another laminate, sealed displacement, the next service and retention of a starter edge.
\item[$A$] The preceding formation and a spare actually held against a distinct stop while the incumbent still supports pressure.
\item[$I$] An initial imprint and actual protected response to an arrested laminate, change to the opposite face and service. The signal has a favourable conditional association with the late load. Later restoration is optional for this event.
\item[$R$] The $I$ history, followed by new pellet production from the operating successor and another actual responsive change, service and production. Initial primer alone cannot pay for two trials.
\end{description}
The events may be required in that order, using a preceding direct reconstruction before the first powered change. They are additional observations on the service process. A blind success never implies $I$. The estimates are unchanged if $A$ requires only the availability of the stop without a separate earlier arrest.

\begin{thm}[Four material requirements]\label{loc:physics-machines-5022}\label{d:rG10}\label{d:G:th:form}
For the stated bounded collar ensemble with fixed $d,m$, independent patches, fixed positive window lengths and rates in compact positive ranges with $h>l$, $p_s>1/2$, there are constants $c_j,C_j>0$ such that for each of $B,A,I,R$, respectively with $j=1,2,d+1,d+2$,
\begin{equation}
 \begin{aligned}
 c_j x^j&\le \Pp(\text{one patch realises the event})\le C_j x^j,\\
 1-e^{-c_j n x^j}&\le \Pp(\text{some patch does})\le\min(1,C_j n x^j).
 \end{aligned}                            \label{d:G:eq:threshold}
\end{equation}
Use a sufficient fixed number of pulses, $0<x\le x_0$, strictly positive initial arrest and primer probabilities, positive probabilities of both capture and noncapture, and the prescribed energy inequalities. The same exponents hold with any fixed additional number of powered changes on $R$, with different constants. They apply to the unassisted port geometry only. Uniform bounds require uniform positive slack in all required factors.
\end{thm}
\begin{proof}\label{loc:physics-machines-5032}
Current requires a grain at $o$. Arrest of a distinct loose solid requires one also at $i$. There is no transmission path from the loaded surface to the pawl through blank sites, and the material channel quenches angular information before seating. An actual response therefore needs at least $d+1$ occupied sites. A second discharge after primer consumption requires the distinct compression site. Disjoint paths or multiple failed attempts do not reduce these site counts. The union bound over subsets of at most $m$ sites (include the recess in this constant) and independence of their retention give the upper estimates.

For the converse, consider a geometry with the stated positive probability and choose a shortest path for counting before deposition. Require just the aperture site for $B$, both stops for $A$, the path sites for $I$, and those sites plus the recess for $R$. Require no other grains. The probability of each event is bounded below by a constant times $x^j$. A shortest path has no chord that skips a vertex. The probability of the required wet locks with faithful signs is bounded below by a constant raised to the fixed $d$. No location is specified in advance by the deposition rule. The same lower bound on retention applies at every site. At the aperture alone the initial compression can seat a laminate.

The first stroke then pays for the protrusion, two-layer extension, transit and displacement. Two successive common service successes have positive probability, with no transfer of the boundary. With both stops present, arrest has positive probability. When a preliminary copy must retain the primer, take one pass without arrest and the direct preload matching the old face. For the joint event, the first arrest in a powered trial establishes $A$ before the trial establishes $I$.

With the path present, require initial arrest, live calibration, first service on the positive face and correct imprint. Requiring the positive face and aligned calibration leaves first-service mass $c_+/2$ conditional on the common wet operations, by symmetry in \eqref{d:G:eq:cal}. Require a primer. After any preliminary pass, a fresh effective sign opposite the last face, successful capture, live propagation, agreement of the final impulse, displacement and service have conditional probability at least $gusp h/2$ in the isolated path. The physical link between the body and its potential service follows from \eqref{d:G:eq:read}. For $R$ require the newly seated part to compress a pellet, execute the next change with that pellet and compress another. The extra factors are at least $q^2gusp h/2$. For any fixed number of further changes, the same positive factors apply successively to each actual successor. All other startup outcomes remain outside this lower event. Independence of patches now gives the lower exponential bound and a union bound the upper one.
\end{proof}

Thus $n x^j\to0$ implies absence with probability tending to one and $n x^j\to\infty$ implies appearance with probability tending to one, under the stated uniform hypotheses. The intensity scale is $n^{-1/j}$. At that scale, formation in any particular patch can remain extremely unlikely. Uniform random global signs may be shared if the conditional lower bound remains uniform. Otherwise one must integrate the conditional result. For instance, a common gate opening with probability one half caps unconditional appearance at one half regardless of the number of patches. Shorting the insulating collar with a direct torque path changes the site requirement. If no bridge can freeze, $I$ and $R$ have probability zero even at high density.

\noindent\textit{Finite accounting.} 
Let $m$ include all passive sites, $m_b\le m\Delta/2$ possible bridges, $L$ transport cells, $M$ slots, and $P$ pulses including initial wetting. The basic case uses $M=1$. Each shutter admits at most one reaction per site, bridge or layer. Two-way clock competitions consume at most one input. Cold bridges need no rewriting and every active domain and propagation front fires at most once in its phase. Choose a constant $a_0$ greater than the number of phases times the largest number of operations per cell, counting both directions, failed activation, washing, quench, ejection, timer drive, pin, pressure holding, sensing and disposal. Then
\[
 N_{\rm op}\le a_0 P(1+m+m_b+L+M)
\]
bounds the operations per patch. It also bounds admitted material up to the largest fixed input per operation. Hardware, spin storage, bonds, latches, passive channel and bin capacity occupy $O(1+m+m_b+L+M)$ cells. Total time is at most the sum of the fixed cutoffs over $P$ pulses in parallel. Choose a positive work charge per operation covering its maximal contact barrier and mechanical work, include idle power times each cutoff and charge the incident strong packets $I$ separately. This gives a finite bound proportional to $N_{\rm op}$ plus the incident packet work and integrated leak. Multiply the work and material budgets by $n$ to include empty and failed patches.

More explicitly, first choose the local clock parameters, finite pulse lengths and per-operation charges. For the one-slot system, choose $A$ above the worst-case nonterminal debits in a period, including the work of compressing a raw precursor, pin reset and any occupied domains. Take $B=2A$, $D=3A$, $I=5A$ and put the initial reserve and open-film work into the counted startup pulse. Only the seated converter can extract the incident stroke energy. The strong drive can be increased at fixed rate contrast by a common load or barrier adjustment, or by allocating several incident work units to a mechanically coupled stroke.

In this model the rate constants and delivered packet energy are independent plant inputs. There is no free energy from a successful prediction. On failure, remaining material and work stay in the actual endpoint or leave as heat and waste. For the scaled passive store family only the exposed slot is active, with a gravity feed that advances one step per withdrawal. Provide a bounded energy drop per moved unit from the stack's charged potential or use a cyclic cell selector. The result for large stores requires the assumed uniform cost per access. A concrete alternative is a collection of passive single-cell wells adjoining a common level surface with one overflow outlet, modelled as a well-mixed finite store. We make no assumption of size-independent transport velocity along an arbitrarily long pipe. The bounded local formation proof uses only one slot.

\noindent\textit{Simultaneous choices and an unconditional gap.} 
All the factors in the success probability below can be realised on one isolated path. For fixed $\ell_0,t_h>0$, $f(k,\ell_0,t_h)$ increases continuously from zero to one. Invert it at $h=.96$ and $l=.04$ to obtain $k_H,k_L$, then choose $k_0=\sqrt{k_Hk_L}$ and $\gamma J=\tfrac12\log(k_H/k_L)$. Choose $J_s=\tfrac12\log19$ to give $p_0=p=.95$ with hard sign propagation. The sum of the two weak rates can be varied without changing their ratio. Set the independent common $m_1$ preparation factors each to $.96^{1/m_1}$, the $m_2$ additional trial factors each to $.95^{1/m_2}$, so $g=.96,s=.95$. Each fixed-window completion or independent holding factor can be set this way, as can $L_d$ by its continuous range. Take $\lambda_u t_u=\log2$ and $\lambda_qt_q=-\log .4$. The initial wet phase can last longer than $t_u$, at the same clock rate. A longer initial exposure also changes the timeout mass in $H_0$, leaving the mark odds fixed. Reserve and duration choices follow the clock choices. The construction therefore uses no observations of the performance being predicted to infer high-pressure success, assay fidelity or the supply rate.

Equations \eqref{d:G:eq:bv} and \eqref{d:G:eq:cal} give
\[
 b=.48,\quad v=.833568,\quad v_-=.078432,\qquad
 c_+=.457,\quad c_-=.043 .
\]
In particular $c_+(v-b)+c_-(v_--b)>.14$. Take the possible collar to be just a chain around an insulator with the separate recess. In the initial adsorption family choose finite $x$ sufficiently large and all wet completion probabilities sufficiently near one that $\Pp(H_0)>.97$ and $\gamma_0>.95$. This includes the first wet arrest, the unprogrammed local locks and the common initial operations but excludes the first strong stroke and the sign alignment. Each of these finitely many factors can be made arbitrarily close to one independently of the two later stroke rates. The deposition range can have a fixed large $x_0$. Under the capped admission variant choose the retention probabilities near one as well.

Grant the blind competitor optimal blind seating on every history, no trial cost, and even knowledge of its own fixed mounting. It has no information about the next effective sign and no earlier way to duplicate a laminate or store a second experiment. Its best direct joint mass on $H_0$ is $(c_++c_-)b$ conditional on $H_0$, since the initial face is random under the common initialisation and both signs have the same direct timing. On $H_0^c$, allow it the maximum advantage of one. The unconditional advantage from the same raw ensemble through the first and next services is then greater than
\[
 .97\cdot .5\cdot .95\cdot .14-.03>0 .
\]
No patch or sign was selected for control. The comparison is with histories lacking the protected signal or a powered substitute, as proved by the physical cut. On an already formed aligned patch, even the one-slot repeated factor separates all such competitors by Theorem~\ref{d:G:th:scalar}. All displayed strict gaps persist for small perturbations by continuity of finite products, root formulas and strict work and pressure margins with wiring and discrete capacities fixed. The crossing law requires the stated independence and storage symmetries.

\subsection{Interruption and replenishment in three mechanisms}\label{d:G:sec:pred}

\subsubsection{A common bound for three mechanisms}

In all three mechanisms an interruption can prevent the final setting from responding to the load. Equations~\eqref{d:vtag:37}--\eqref{d:vtag:39} and~\eqref{d:vtag:50}, together with the bearing parameters above, determine the bound without any statistical fitting. Let each demand have an independent, equally likely sign. Fix a compulsory two-setting channel for which the probability of service after activation is bounded by the envelopes of Theorem~\ref{d:G:th:pair}, and a bound $\delta$ on model disagreement. The envelopes need not be attained and may ignore other hazards. With probability $\rho$, independently interrupt the signal carrying the sign to the final actuator. In the interrupted branch the effective setting must be shared under both drives, allowing a blind randomised fallback. The intervention cannot bypass the compulsory load. It can be implemented analytically by fixing the detent with an independent clutch. For the bearing clamp the final angular impulse can be blocked while seating work is still required. If a hardware restriction makes a common live setting impossible, keeping the lost outcome as a failure is valid. Any new command must still deliver the required service.

\begin{cor}[How much interruption a service guarantee permits]\label{loc:physics-machines-5077}\label{d:rG11}\label{d:G:cor:pred}
Let $U_*$ bound performance when both drives use the same setting and $V_*$ bound it when each can use its own setting. For every such intervention with $U_*<V_*$,
\begin{equation}
 \frac{\Pp_\rho(\fl)-\delta-U_*}{V_*-U_*}\le1-\rho,\qquad
 \Pp_\rho(F_r)\le\left[\min\{1,\delta+\rho U_*+(1-\rho)V_*\}\right]^r.   \label{d:G:eq:dose}
\end{equation}
The subscript on the probability denotes the law with the stated interruption probability. The repeated bound requires the one-period hypotheses at \emph{every} history reached. Otherwise it applies only to paths that remain in rows satisfying those hypotheses. To preserve a prescribed level $S_0$, the interruption fraction cannot exceed $1-(S_0-U_*-\delta)/(V_*-U_*)$. Without any intervention the fraction $(S_0-U_*-\delta)/(V_*-U_*)$ is a lower bound on paired responsiveness whenever the service guarantee is at least $S_0$. These fractions refer to a paired counterfactual, not a fraction of actual trajectories performing material trials.
\end{cor}
\begin{proof}\label{loc:physics-machines-5085}
Use the same interruption coin in the two counterfactual experiments. The event $D$ of Theorem~\ref{d:G:th:pair} has probability at most $1-\rho$. Apply \eqref{d:G:eq:resp} at every eligible attempt, then multiply conditional bounds. The slope one in normalised units cannot be reduced uniformly. A costed exact signal on every uninterrupted branch, a symmetric compulsory match channel and a blind default on interruption achieve equality with $\delta=0$ when common costs are paid in advance and terminal probabilities include all loss. A funded slot permits deterministic transmission of a reliable mechanical sign at positive cost.
\end{proof}

All inputs are dimensionless probabilities. The clock terms use the product of rate and exposure, and the energy contrasts use energy divided by the specified fluctuation scale. $U_*$ and $V_*$ are measured or bounded from forced terminal settings, with all earlier uncertainties removed in the favourable direction. A change to the effectiveness of a standby pump, an extra correction after the clutch, or a cue that directly rotates the face would require computing a different cut. A hidden load that is perfectly known at entry invalidates the blind coupling if it can still affect the detent after the interruption. The equation bounds performance from above. The actual decline for a particular program need not be linear.

\noindent\textit{C, continuing catalytic compartment.} 
On the covered setting interface, $x=0$ and the second actuator has two detents. With $\mathcal R_j=f(j,1,2)$ the two repairs in \eqref{d:vtag:38} are mandatory. Even with correct catalyst selection, timely promotion and free cleanup, the matched repair probability is below $.819$ and the opposite probability below $.737$. In particular, a refusal at an empty socket can keep the incumbent operating. It cannot remove the two repair obligations. Using the detent rather than the presence of a spare avoids counting that fallback as death. The regular reference has no extra switch. The discrepancy bound used in the fixed operating proof is $.001$. The common and informed bounds are therefore $.778$ and $.819$. These bounds apply only to the covered detent interface. A repair actuator with a different range requires a separate analysis.

\noindent\textit{X, lossy exchange.} 
The two initial splits are $(3r+B,0)$ and $(2r+B,r)$ with $B<r$, and the prefix takes at most $B$ from the high store. Each member needs $r$. In the first split the low store must receive a transfer. In the second, spending $2r$ on transfer leaves strictly less than $r$ at the high store. The detent in \eqref{d:vtag:39} gives routing probabilities $.95$ and $.05$ before the common hazard and timeout factors. Hence the common bound is $.5$ and the informed bound $.95$. A change of stream after loading cannot redistribute the actual stores. The same conservative discrepancy allowance covers comparison with the no-change law. This decision changes routing and implies no replacement of a catalytic part.

\noindent\textit{Bearing, initially full slot and aligned contacts.} 
Use terminal slip alone as the compulsory channel, even granting perfect build and seating. Then $U_*=(h+l)/2=.50$, $V_*=h=.96$, $\delta=0$. The probability of service from a full slot after costs is $S_0=(1-u)b+uv=.656784$. The opportunity restriction and survival through the probe make this envelope conservative. The exact no-trial ceiling including common preparation is $.48$.

The interruption thresholds appear in Table~\ref{d:tab:interrupt}. Table~\ref{d:tab:cross} gives the corresponding supply calculation in Section~\ref{d:sec:crossnew}.
The three guarantees are therefore impossible above interruption fractions of approximately $.73171,.09111,.65917$ respectively, with exact cutoffs from \eqref{d:G:eq:dose}. In $X$ a ten per cent interruption rate already gives a ceiling of $.906<.91$. When half the signals are interrupted, the bounds for $C$ and the bearing do \emph{not} establish failure of their stated targets. The proof of Theorem~\ref{d:V:thm:joint-return} also gives the stronger pre-report products $.815(.999)-.02$ and $.95(.998)-.02$ on its covered construction. They can be substituted for $S_0$ for those choices only. Table~\ref{d:tab:interrupt} uses the conservative bounds.

\subsubsection{Physical changes on successful paths}
Use the compulsory detent ceilings $U_i=.778,.500$, $V_i=.819,.950$ and $\delta_i=.001$ for the catalytic and exchange interfaces respectively. Give the catalytic comparison a free correct tip. A single surviving branch contributes at most $V_i/2\le U_i$. These are the per-draw bounds used in Corollary~\ref{d:G:cor:pred}.
For an actual count, take $Q=1$ on a paid detent change and $0$ otherwise. Suppose that both compulsory channels retain these bounds throughout the counted paths, including fallback, that $x_1=0$, and that changing the effective detent requires the counted actuation. Given the starting sign, summing the \emph{joint} service mass with the old sign over both draws gives at most $B_i=U_i+\delta_i$ even if the decision to stay uses observations. Indeed, under either draw it is bounded by the terminal envelope for that old sign times a probability at most one. Free terminal selection has unconditional bound $D_i=V_i+\delta_i$. Hence with $N_r=\sum Q_t$ and weight $0<z<1$ for each of the $N_r$ changes, the probability of service with at most $k$ changes satisfies
\begin{equation}\label{d:I:eq:use}
 \PP(F_r,N_r\le k)\le z^{-k}[(1-z)B_i+zD_i]^r .
\end{equation}
Apply $\E[\one_{\fserv}z^Q]=(1-z)\PP(\fserv,Q=0)+z\PP(\fserv)$ conditionally on each preceding history and iterate. For example $z=.1$ gives $.7831$ and $.546$. Taking $k\le r/500$ gives factors below $.79$ and $.91$ respectively. These estimates count physical detent changes. To count correct transfers with renewed readiness we need a stronger condition. On strictly matched paths, the fresh input alone limits the mass of paths without a change to $1/2$. Thus
\[
 \PP(\text{matched through }r,\ \text{at most }\kappa r\text{ correct turns})
 \le [z^{-\kappa}(1+z)/2]^r .
\]
For $z=1/2,\ \kappa=1/32$ this factor is below $.79$. Indeed, from commissioning mass $p_A>0$ the matched event has probability at least $p_A l_i^r$ by \eqref{d:eq:k}, so the fraction with so few changes is at most $p_A^{-1}(.774/l_i)^r$. This tends to zero exponentially at fixed $p_A$. A ban on all changes, or a permanent loss of the only site making them, eliminates its repeated advantage. These bounds do not infer correct transfers from changes alone.

\section{From local contacts to the service law}\label{d:block:13}
How could the control circuit itself form? We first bound the probability of obtaining a usable set of contacts, then identify which successful paths of the learning experiment those contacts can implement. The entrance distribution has to include the costs of finding the settings, storing the evidence and commissioning the apparatus. It cannot be obtained by conditioning only on a successful first response.

\subsection{Physical requirements for formation}\label{d:I:sec:question}\label{d:sec:law}
\begin{figure}[htbp]
\centering
\includegraphics[width=1\linewidth]{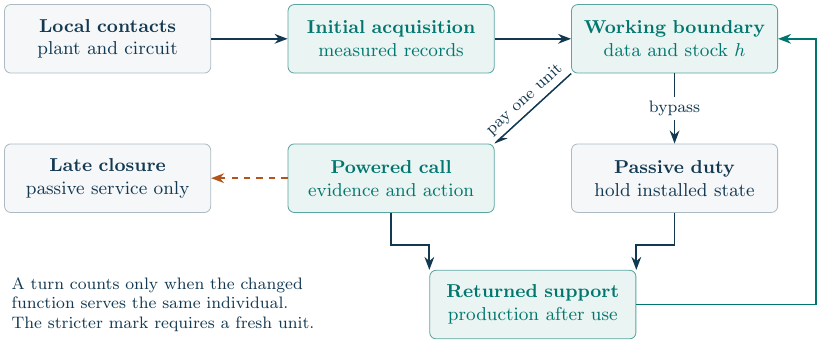}
\caption{From acquisition to repeated operation. The state retains the fitted records and pellet count $h$. A late closure can lead to permanent passive service until failure. Production follows use, including on the path back from a powered attempt.}\label{d:I:fig:process}
\end{figure}

To see why successful operation alone cannot establish formation, add inert control material to the unpowered system. Give it zero contact strength in the transverse direction, so the control outlet has no causal parent in the test volume. Retain all the equations for an externally fitted circuit when one is installed. The original conditional conclusions are unchanged. Without installation, induction over the local contacts shows that the outlet remains silent at all times and in every volume. The independent bearing of Section~\ref{d:G:sec:medium} may still form. Similarly, changing the chemistry of a storage medium to one that erases every new record at closure preserves a first actuation and can eliminate every second protected return. The following local laws specify the additional physical conditions needed for formation.
Figure~\ref{d:I:fig:process} shows the order of the decisions. A missed deadline during re-engagement can prevent further attempts while service continues. Such a path counts towards service even though re-engagement has failed.

\noindent\textit{Order of limits.} 
Fix the two accuracy requirements $0<\eta<1$, $0<\epsilon_0<10^{-4}$ and any finite certification horizon $r_0\ge1$. Choose finite counts, memory and price bands once. Keeping the physical size fixed, we then let the number $r$ of demands on that device grow. Only after this limit may capital be increased. Independently we study deposition in $n$ regions, including the diversity regime $2^L\asymp n$ of the protected program. Constants uniform in $L$ will be identified. Unless otherwise stated, asymptotics in $r$ for individual matrices keep the hardware, deadlines and rates fixed. We assume no uniform positive lower bound on survival over all $r$.

At each deadline, count compulsory service even after the adaptation apparatus has been disabled. Distinguish a cleaned, powered return on which the rule can act, a return with new power already in hand, and a return with all local judgements correct. Treat them as different restrictions of one marked law. On a correct reversal a serviced wall must use the newly seated, appropriately reacting tip and matching repair setting. The exchange pair must move the routing detent and make both maintenance payments. In either case, acceptance depends on the physical observations, including missed receipts. For the broader events, the calculations include false certificates and their subsequent physical effects. Costs use \eqref{d:eq:charge}.
\subsection{Contact rules for the two learning systems}\label{d:I:sec:medium}

We specify the laws by layers of material and by the operations available at their contacts. The only spatial templates are passive boxes, straight lanes with terminal stops, an insulating partition with bounded pores and the surfaces of the work, damage and load reservoirs. There is no initial logical site, connected conductor, program seed, comparator, fitted polarity, memory word or processing element. As in the preceding physical models, we assume ideal hard yield thresholds and driven irreversible attachment. The sharp results below depend on both assumptions.

\subsubsection{Reservoirs and the material that can occupy them}

\noindent\textit{Catalytic lane.} 
Use the bounded passive lanes, binary feed, exclusion and ordered pulses of \eqref{d:vtag:51}--\eqref{d:vtag:55}. At most $m_0$ single clamps can form. With probability at least $c_g c_g'>0$ a lane has two positions and a conducting end. A grain is retained at a position with probability $1-e^{-a_i x}$, $0<a_-\le a_i\le a_+$, independently conditional on geometry. One can use the capped-impact variant of the protected program for a hard input bound. In either case, for $0<x\le x_0$ the retention probability lies between $c_x x$ and $C_x x$ and absence is at least $c_0>0$. For the uncapped law, integrating $a_i e^{-a_i x}$ gives $c_x=a_-e^{-a_+x_0}$, $C_x=a_+$ and $c_0=e^{-a_+x_0}$. For a cap of at least one incident grain and $a_+\le1$, retention is at least $a_i(1-e^{-x})$ by considering the first grain alone and at most its uncapped value. Thus the bounds with $C_x$ and $c_0$ still apply. The best common lower coefficient over such caps and rates is $a_-(1-e^{-x_0})/x_0$. Indeed, $(1-e^{-x})/x$ decreases with $x$ and equality is attained at one admission, $a_i=a_-$ and $x=x_0$. The uncapped lower coefficient works for every cap exactly when $e^{-a_+x_0}\le(1-e^{-x_0})/x_0$. With $a_-=a_+=.1$ and $x_0=1$, one admission gives $.1(1-e^{-1})<.1e^{-.1}$. The simpler lower coefficient $a_-e^{-x_0}$ always suffices. These two positions will also be the ends of a possible control path. The two-position geometry suffices for the sharpest duration example.

A chain grows by paid single additions against a face. In the first $L-1$ copying competitions the odds of agreement are $L e^j$, $|j|\le j_0$. The tip has mismatch probability in $[\rho_-,\rho_+]\subset(0,1)$, independent of the bath. The two tip colours are equally likely on a completed initial chain. After seeding, only an occupied face can grow the two-link spacer to support extension. A completed chain engages its own or an available adjacent clamp by the competing capture clocks. The moving stream cannot power the wall. A separate raw field acts on every opposed loaded contact. With tip $t$, input $e$ and independent dissipation rate $b_f$, use
\[
 k(t,e)=\nu e^{-\beta B_f+\beta J_f\one_{\{t=e\}}},\quad
 f(k,b,T)=\int_0^T k e^{-(k+b)s}\dd s .
\]
During an early exposure of length $t_s$, stored strain relaxes at rate $\ell_s>0$. The probabilities of a strain at the strobe and of a later useful wall conversion are
\begin{equation}\label{d:I:eq:chem}
 A(k)=\int_0^{t_s}k e^{-(k+b_f)s}e^{-\ell_s(t_s-s)}\dd s,\qquad
 V(k)= f(k,b_f,t_p).
\end{equation}
These follow by conditioning on the first conversion. Charge any further storage delay by its survival factor. The tangential force cannot displace an unstrained word, since $E_0<J_m$. On a loaded one, $E_0+E>J_m+J_{\rm eject}$ pays displacement and ejection. The probability of slipping in $t_m$ before relaxation is $f(\zeta,\ell_s,t_m)$. There is no open intermediate state. Failure to displace can leave the incumbent in place. The consumed spacer needs two new paid attachments, now from the seated word. At small positive $\ell_s$, both functions in \eqref{d:I:eq:chem} increase on the chosen finite rate interval, by continuity of the derivative at zero. Thus, for equiprobable high and low contacts, the covariance of strain and a fresh forced test under the same bath is
\[
 [A(k_H)-A(k_L)] [V(k_H)-V(k_L)]/4>0.
\]
Resetting the strain before the pulse eliminates the powered movement. The physical assay precedes the indispensable use of that very word.

The pressure reservoir starts each demand with reserve $b_0$. Choose leak $j\le b_0$, terminal draw $b_0<D_b<I-b_0$ and effective impulse $I>2b_0$. Overflow clips early arrivals to $b_0$. Only the terminal wall pulse can deliver $I$ against this draw. Losing the sole seal vents the wall. At an operating terminal event we can require a strictly positive residual after restoring $b_0$ by taking $I>D_b+j$ with slack. Any additional work taken from the stroke below is budgeted over and above $I$. Chemical preparation fuel cannot replace this current. The old-duty interval, with paid maintenance and bounded leak, lasts through commissioning.

\noindent\textit{Exchange pair.} 
The fixed resources of \eqref{d:vtag:37} are two separate leaky stores, two covers with indispensable maintenance loads, and a lossy channel. Start with passive seats. A projecting clamp on each seat can hold a cover from the unpolarised feed. At a covered seat, an incident packet can perform work. Without the cover, it passes straight through. Two successive layers bind by independent finite-rate additions before a wash. Incomplete faces cannot support pressure. Each cover provides the local edge required for making disposable test shells. A lateral channel moves one unit of work to the other seat for every two units consumed, dissipating the difference. Contact and compression work, the initial old-duty reserve and the two cover materials are paid.

Define the individual only once both persistent seats operate. No change of members is allowed. This extends the model to include formation of the \emph{plant} in $\ex$. The fresh split, decay, compartment guards and loss channels of \eqref{d:vtag:37} begin at loading. We give their calculation in Section~\ref{d:sec:learning}. The added cover construction does not change the conditional loaded law.

\noindent\textit{Physical operations at a port.} 
A loaded surface can press an adjacent two-position lamina, move a stop, admit a packet, or change a contact barrier. Motion is possible only above yield with the required work. A terminal event leaves a local occupied or unoccupied face until the next paid quench. Load, repair, damage, survival through the exposure, installed detent, stock contacts and occupancy can thereby be sampled at their registered physical times. The loss of an exposed test member leaves a physical failure mark. Absence of a completed read leaves a distinct local readiness flag unset. Washing and reusing a surface costs material, time and work.

The assembled circuit must connect these surfaces to memory, combine the flags and drive the shutters. No sensor reads the hidden input directly. In $\ex$ only the sum node and the prescribed guard outcomes are accessible, with local transfer feasibility resolved after commitment. In both systems the active control area is insulated from the continuing load during the initial formation pulses. Normal force at the end of those pulses closes the insulating gap equally on all regions.

\subsubsection{Assembly of decision and memory material}\label{d:I:sub:stack}

\noindent\textit{Local rule.} 
In a rectangular cavity place a neutral lattice of passive adsorption positions. In its first finite layer each position can capture one polarised grain with a subset of its nearest-neighbour faces open, with input or output orientation, positive or negative contact, and a local yield in one of a fixed finite set of bands. An inert closed grain is included. Each choice is an ordinary local species, with a fixed positive rate independent of the plant, coordinate, neighbouring logical role, load, or later outcome. Equivalently use independent face adsorptions on a grain followed by solidification. Unjoined faces are insulators.

Two neighbouring wet grains with compatible faces bond at a positive rate. Unbonded faces stay open circuit. At every closed wall, the same rule blocks transmission through the wall. The number of faces and local species is bounded independently of the size and program. A fixed finite number of exterior contacts can couple to the raw surfaces. Include their signs and the choice of connected or insulated faces in this same growth experiment.

During a driven substep each open input adds a signed impulse of unit magnitude for an active neighbour and zero otherwise. A fixed bias can be obtained from a face touching the uniform drive. During an enabled writing phase, a bistable domain latches high if the sum exceeds its threshold and returns to the low position if the sum falls below it. In a closed phase the previous position is held. A bounded periodic sequence of fields separates sensing, writing and reset. The phases can be distinguished by the orientation of a local face. The energy to restore the amplitude of each signal and to drive every output comes from a charged pulse, with issued load bounded by the degree.

A commanded write is enabled only with the actual paid supply. Above threshold the caught position is attained within a fixed positive tick under the hard motion law. The model does not assign a probability of correct operation to a gate. We allow perturbations of unit couplings and half-integral thresholds within open neighbourhoods that preserve all local truth values. There is no thermal rewriting of dried contact geometry within the applied work range.

In further layers a wet frontier can bind another grain while a neighbouring contact supplies a template. A local match of species has an energy advantage $J_c$ per contact. For an alphabet of $a_c$ alternatives, equal attempt frequencies and $h_c$ repeated contacts, competing attachments give
\begin{equation}\label{d:I:eq:copy}
 \PP(\text{wrong type}\mid\text{addition, correct parent})
 \le (a_c-1)e^{-\beta h_c J_c}.
\end{equation}
One can use a separate two-state competition for each face. Repeat contacts with the same rule for bond and phase attributes. During growth, an insulated transverse face can transmit shape between layers. Transmission ceases on drying. Alternatively a strictly exclusive shape fit permits only an identical type to advance. Neither rule corrects an erroneous parent. Use the same deposition and hardening shutters in every region. All incoming grains, including those washed away, have a finite slot budget. A first-event race admits one input, with no admission on timeout. A bound on incident preparation and idle energy per opportunity is included even on a timeout.

The wet copying face is insulated after drying. A driven catch supplies independent private bits. With two symmetric first-arrival clocks, the bit is fair conditional on completion. Timeout is a separate outcome. Charge draws, writes and holding. In the probability bound below write $a,h,J,\lambda,t$ for $a_c,h_c,J_c,\lambda_c,t_c$ of the copying rule.
\subsection{Assembly before the first signal}\label{d:sec:assembly}

To determine whether the device can form before any useful signal arrives, we first bound the probability that local contacts assemble the hardware for a specified finite program.
\subsubsection{Local support for the entire program}
\begin{lem}[Assembly with no installed seed]\label{loc:physics-machines-5193}\label{d:rS20}\label{d:lem:assemble}
Fix any finite set of serial physical ports and a bounded algorithm using finite control, bit operations, paid private random draws, tests of local guards and reads or writes on a fixed number of binary tapes. Let the number $S$ of cells per tape vary while the algorithm stays fixed.
There exist a finite integer $D_0$ independent of $S$ and a set of first-layer configurations specifying at most $D_0$ local choices such that copying a configuration to $S$ layers implements the algorithm on initially blank writable registers. Each elementary single-head transition takes a bounded number of local substeps independent of $S$. Simulating a multi-head instruction can require a scan, which is charged for its length. More generally, different first-layer outcomes in the same cavity under the same law can realise any one of a finite collection of algorithms.

For one such design, let $D_1S$ bound the number of subsequent attachment and bond specifications. If each required first-layer choice has conditional probability at least $p_0$ given the preceding choices, the probability $\pi_{\rm hw}$ of assembling the design satisfies
\begin{equation}\label{d:eq:layout}
 \pi_{\rm hw}\ \ge\ p_0^{D_0}\left[1-D_1S\big((a-1)e^{-\beta hJ}+e^{-\lambda t}\big)\right]_+ .
\end{equation}
Here $a$ bounds the copying alphabet, $h$ is the number of matching contacts, $J>0$ the match energy per contact, $\lambda$ a lower bound on the total rate and $t$ the duration of a subslot. The constants $D_0,D_1$ are independent of $S$. They can depend strongly on the program, precision specification and port alphabet.
\end{lem}
\begin{proof}\label{loc:physics-machines-5203}
A positive face at threshold $1/2$ copies its input. Two at $3/2$ give AND, and a negative face with unit bias at $1/2$ gives NOT. A copying element with two output faces duplicates its signal. An enabled data bit is $(e\wedge d)\vee(\neg e\wedge s)$ for old value $s$. Thus no integer lies at a threshold. Small errors preserving the finite truth tables are allowed.

Encode the finite control at the unique head. A simultaneous head move, symbol overwrite and new head assignment at a cell is a function of its word and the two neighbouring words. To detect a boundary, a cell reads a contact that is always high for a neighbour and low across a wall. A single uniform initialisation stroke sets the head only next to the missing predecessor. External data ports touch only that end. A fixed number of simulated heads can be served by scanning their marks. Carry the marked symbols and both boundary flags in finite control. Write the simultaneous commands in a second sweep on separate tracks for old and new marks, then shift the new marks once. A move into a wall leaves the head in place. Charge $O(S)$ cell moves per such instruction. This reduction covers branches, loops, restoration of scratch space and commands issued from a terminal register.

The connections in a layer can be routed using only bounded-degree faces. Form disjunctions of minterms of the local truth table with binary trees and binary forks. For each bit and direction, allocate a different axial column. A column domain has one axial input from the predecessor, one axial output to the successor, a positive lateral input, a negative lateral input, and a lateral read face. In the loading phase, for old local bit $d$ drive the positive neighbour at $d$ and the negative one at $1-d$. With threshold $1/2$ and any axial value $a\in\{0,1\}$, the sum $a+d-(1-d)$ gives exactly $d$ after thresholding.

Hold the column, set the two lateral drivers to zero, then shift once by a simultaneous write from the old axial values. Hold the result for reading. A missing predecessor supplies zero. The opposite direction uses its own column. On a column loaded with ones this also implements the neighbour-existence test. A fork of a common field bit $b$ permits the two lateral drives $b\wedge d,b\wedge\neg d$ using only fixed signed faces. Each of the two phase transitions allows a full local settling time. Thus the same site never has to convey two independent old values on a single domain. Terminal ports feed separate receiving positions and have no downstream taps into other logical layers.

For $b$ binary inputs and $c$ next-word bits, form the conjunction of the input literals for each possible input word and OR the required conjunctions for each output. This supplies, for instance, a bound $8c(b+1)2^b+4(b+c+1)$ on Boolean operations and forks before routing, by binary trees and De Morgan's law. It is the \emph{local transition} on tape symbols and states. No table of future observations, learned parameters or accepted actions occurs here. One can instead synthesise the elementary arithmetic directly.
Within a layer route wire segments on a rectangular grid with isolated bends.

At a crossing of opposite pairs with incoming bits $a_1,a_2$ on adjacent sides, fork both, compute the middle XOR, fork it, and cancel with the other input along the corresponding outside sector at each exit. For inputs $s,t$, NAND nodes $h=\neg(st),\,p=\neg(sh),\,q=\neg(th),\,o=\neg(pq)$ lie at the centre, two sides and far end of a planar diamond. The inputs have outside paths to $p,q$. Split high-degree nodes by copies. This supplies the planar XOR. When two paths in the same network reconverge, crossing an earlier wire with a later one can create a spurious combinational cycle.

Order the finite local operations in levels and carry the needed bits forward on parallel tracks, permuting them only by adjacent exchanges in that level. Place a fork or a two-input operation only on contiguous tracks. Every dependency at a crossing now points into a later sublevel. Old sources and next-bank sinks can occupy opposing ends of this strip. Return the next bits to the old bank in a separate phase by paths around the strip in reverse boundary order, choosing the final permutation accordingly. Arrange column input and output branches as terminals between banks, with each required order obtained by a further strip of permutations.

One can separate this routing into a strip from the old bank to the column drivers, a strip from the held receivers and the old bank to the next word, and a return strip. In any shared routing area of two strips put a masked input and a held output on each side of the crossing. Feed zero on the inactive input and transfer through an OR and fork, sampling only the active receiving latch. The strips run in separate fixed phases. Within each strip use the level ordering just proved. A uniform field need only enable loading, shifting, calculation, transfer and the fixed routing phases.

For a longer fixed strip, repeat its settling ticks with the banks held. Its depth affects time, without requiring a distinct material type for each instruction or tape position. This constructs a finite repeating rectangle. Its truth table describes one instruction on local symbols, with no table of future observations or fitted responses.
The construction also gives an algorithm for bounding $D_0,D_1$. Count the cells of the routed rectangle including guard bands and the terminal contacts. Count at most one type, six faces and six bonding tests per cell in the simple cubic version, increasing the count for the fixed number of phase and bias contacts. Extra blank lanes can be insulated. An arbitrary finite collection uses a rectangle large enough for its largest member. The same local distribution applies to every layout, with no conditioning on obtaining the one used in this construction.

Count positions, faces, exterior contacts, biases and bonds of this rectangle and its fixed guard bands. In a race among at most $a$ types with rates in $[\lambda_-,\lambda_+]$, a specified type arrives first by $t_0$ with probability at least $\lambda_-(1-e^{-\lambda_- t_0})/(a\lambda_+)$. Include required bonds by their analogous probabilities and required absences by their no-arrival probabilities. Their finite minimum bounds the corresponding first-layer factors. At a correct template the undesired aggregate odds are at most $(a-1)e^{-\beta hJ}$ for equal attempt frequencies. Require the copying bound also for face, bond and phase attributes, or use exclusive shape fit, including a completion window for each required bond.

An independent, fixed per-bond miss rate on every subsequent layer would invalidate the uniform bound. Multiplication for the first layer followed by the union bound at the first copying error gives \eqref{d:eq:layout}. Taking both terms in parentheses at most $1/(4D_1S)$ costs $O(S(1+\log S))$ contacts and at most $O(S(1+\log S)^2)$ serial growth time with bounded subcontact preparation time. The wet copy track has no signal path when dry. Allow for the cost of activating every site on each working tick.
The repeated contacts discriminate the same template, so they require no new independent first-layer labels. For $D_1S>0$, it suffices to choose the contact count $h_c$ and waiting time $t_c$ so that
\[
 h_c\ge\frac{\log(4 D_1 S\max(1,a_c-1))}{\beta J_c},
 \qquad t_c\ge\lambda_c^{-1}\log(4 D_1 S).
\]
A sufficient work reserve is the product of the serial duration, the material bound and the power per site. Exclusive shape fit removes only the fidelity term.
\end{proof}

\noindent\textit{Dependence of assembly probability on memory size.} 
The first layer is a random interacting circuit. Learning begins only after formation. The factor $p_0^{D_0}$ can be extremely small, including when $S=1$. The argument requires more than a positive probability of forming an arbitrarily long prescribed molecular word. For a fixed accuracy and interface, the initial random layer has fixed area. The probability of successful assembly can then stay bounded away from zero as the memory grows. With independent copying errors bounded \emph{below} by $\delta>0$ per essential column and no correction, the probability of error-free copying across $S$ such steps is at most $(1-\delta)^S$. One would then need a different volume or a construction that tolerates errors. If an exact family of layouts requires $k$ disjoint local matches, each of conditional probability at most $p_1<1$, its probability is at most $p_1^k$ for a single layout, or the sum over their mutually distinguishable descriptions. A prediction for finite volume must therefore account for the number of admissible circuits.

A second construction generates variation by branching into separate material channels, at an additional material cost. At each free binary face let a growing strip bifurcate into two separated channels with complementary polarities, one to each daughter. A double-ended polarised grain with opposite ends under a transverse field implements this rule. For each branch, pay for one split and for copying the earlier faces, with all subsequent physical regions distinct. For $D$ such binary choices every string occurs exactly once after $D$ levels, by induction. Multiway choices use a fixed binary code with unused outcomes inert. Separate all the leaves before any boundary is charged or any program starts.

Failure to copy or reach all leaves by the cutoff is bounded by the same union estimate as \eqref{d:eq:layout}, now with the full number of attachments, including insulated transport. For example $2^D$ leaf boxes at spacing at least the box width can be placed in order on a line. Each level routes a parent above the midpoint of its two child intervals to their midpoints with unit translations on disjoint tracks. At most $O(D^2 2^D)$ elementary bit translations suffice in units of box width before reliability overhead. Thus this variant pays exponential material, time or parallel capacity for exhaustive variation. It needs no initial specification of the winning word, no decoder of success and no choice among living individuals. We use independent first layers for the main probability law.

\noindent\textit{Constraints imposed by the chemistry.} 
The construction can fail under other local laws. If all transmitting faces are positive and threshold operations are monotone, the local network with fixed initial state and clock preserves the coordinate order of input histories, by induction over updates. A required inverting dual response on a single uncoded bit then cannot be implemented without complementary inputs or another nonmonotone operation. Inhibition or an equivalent physical encoding is therefore an essential assumption. In the construction of \citet{citeDoty}, a seed for a universal tile set is computed from a specification of the system to be simulated. The construction supplies no probability law for drawing that seed in the present model.

Our calculation uses powered dynamics, repeated copying and an explicit probability of contact configurations. It makes no claim that its hardware is typical of arbitrary matter.
In the following calculation the first layer is random. The exhaustive variation estimate applies to a different allocation of the available material.
The finite constants may include independent control volumes for isolated monitoring. When each error term in the parentheses in \eqref{d:eq:layout} is at most $1/(4D_1 S)$, the bound is at least $p_0^{D_0}/2$.

\noindent\textit{Implementing the ports.} 
The finite laws for clock rates, shutters, packet guards and adjoined states in the protected program are physical primitives. To specify their coupling to a randomly assembled circuit, take repeated two-position contact faces at occupied stops. Local compression presses a sampling face to its occupied value during a prepaid snapshot. If the sampling face is empty at the deadline, the readout is low. A separate flag indicates whether the monitor is active. A contact facing a movable gate supplies force when a release line is high. The power packet and any barrier costs are debited before actuation. Exponential first-event marks are retained by a one-position catch until read and erased. A series of normally closed contacts, one at each indispensable work or capacity permit, realises conjunction. Severing supply makes the write impossible. The $w/C_{\rm node}$ sensing node is the powering node itself in Definition~\ref{d:def:sensor}, with $C=C_{\rm node}$. By Proposition~\ref{d:rV85}, producing a reading higher by $\Delta m$ at that node requires $C_{\rm node}\Delta m$ added work. This statement concerns the specified interventions.

For an integer store, an exact readout can use a movable piston displaced by one unit per packet, with a clamped position at the snapshot. A balance beam adds the two displacements in $\ex$. There is no measuring contact on a separate pan. An opposed scan with steps equal to half the current physical range, then a quarter and so forth, and a return stroke after overshoot, gives the binary count by successive comparison. A stack of one-to-two levers or binary length stops supplies those increments. The stacked identical elements grow by the contact-copy rule, with finite terminal connections included in $D_0$.

Equivalently, a packet register can carry the binary state itself with paid ripple updates and a latched full flag, using the guarded integer transitions of the protected program. In the latter description prepay the maximum total cost of the monotone fill and fund the actual carries on each admitted transition. The total work of filling can remain linear in $W$. A binary counter advancing from zero to $W$ flips at most $\sum_{j\ge0}\lfloor W/2^j\rfloor\le2W$ digits, and a partial monotone sweep costs at most twice its length plus the word width. Reserve carry capacity, charge resets and use a separate prepaid pulse account for writes on the sweep. The atomic count changes once per admitted jump. This implementation uses the guarded event description with no time-resolved tap into a carry, or uses the snapshot mechanism. The assembly process must also produce the binary counters and comparators. Integer packet levels and the existence of paid work and damage measurement surfaces are the physical assumptions.

In particular the protected monitor and the actuator processor can occupy separate cavities with only a timed contact between them. The face that transmits a high pulse may touch the foreground only at the fixed strobe, independently of any intermediate state. No early channel exists through elapsed time, memory, unused power or a disposal port. Insulate the unused physical outlets. Opening them creates a different observable experiment. The same template, copied or shared by multiplexing, serves target and shell. Include the port permutation in the random contacts. The table of enabled dry mechanical contacts is measured by operation on isolated copies, with conversion disabled. The software receives no prior indication of which axis is safe.

\subsubsection{The occupied boundary and the work cut}\label{d:sec:boundary}
On the control faces use the same roughness law at intensity $y$ on the $d-1$ internal rough positions of a trench of $d\ge2$ links and at the separate recess. Adjacent occupied faces alone can lock. If each link transmits at least a fraction $\chi_{\rm link}\in(0,1]$ of the incident pulse, a pulse exceeding the largest yield divided by $\chi_{\rm link}^d$ suffices. Charge its incident work, including all intervening latches. Material transfer along the wall cannot reach this inlet. The clock field alone cannot operate an active port.

For the copying and capture calculation see \eqref{d:I:eq:body} and its proof. The per-build bound $p_d$ on copying an opposite tip gives $(1-p_d)^j$ as an upper bound on the probability of obtaining no variant in $j$ potential intact attempts, before adding separate losses. Write $\ell=\ell_s$ for the relaxation rate in \eqref{d:I:eq:chem} and $\lambda_m=\zeta$ for the slip rate (per unit time) in \eqref{d:vtag:55}. Then $f(k,b,T)=k(1-e^{-(k+b)T})/(k+b)$. The rear spare can be removed before movement while the incumbent serves. Deleting the newly seated word vents the sole pressure path. Deleting its projection prevents a new preparation while current pressure can remain sufficient.
During the initial pulse grains can initiate a line. Afterwards only a projecting end can start a transverse extension.

An unsupported line washes out and cannot supply current. Two additions make the projection. A shear strips it. One initiation per face and one generation are admitted per pulse by the common shutters. Direct capture can push out a word at the same stop. Protected growth disables that inlet and attempts capture only at an adjacent rough stop, paying to compare the tips for equality, then washing and retrying if necessary. Track unreacted fuel and converted strain separately. Quench expiring loads and confirm the seat before restoring a used projection. Only the same seated tip passes the independent compulsory stroke. A pulse applied after releasing its strain cannot move it. With equal priors, opposite tips and common holding and renewal factors, the expected improvement in service before applying those factors is $f(\lambda_m,\ell,t_m)(A_H-A_L)(V_H-V_L)/2$, by subtracting the stay loss from the flip benefit. Randomising the actual movement independently of load and input removes this association even at the same marginal frequency. Randomly enabling the strain gate merely scales the association by the enabling probability. For unequal route costs use the paid comparison in \eqref{d:vtag:13}.

\noindent\textit{Exchange pair.}  Two occupied seats each require two paid binding additions to retain a cover and pass a pressure stroke. Their joint event has positive probability conditional on contact, since each required addition with rate at least $\lambda$ has probability at most $e^{-\lambda t}$ of missing its own deadline $t$. Both members persist. A disposable pair requires two shells, two copies and two damage sites. Only the summed store and licensed guard outcomes are readable before commitment. A split remains fixed even if the stream changes after loading. For nonmaintenance high-store prefix debit $C_0\le K$ let
\begin{equation}\label{d:eq:x}
 \begin{gathered}
B=2K+2,\quad r_X=B+1,\quad W_X=4r_X+B,\\
 (w_H,w_L)=(3r_X+B,0)\ \text{or}\ (2r_X+B,r_X).
\end{gathered}
\end{equation}
Both totals equal $3r_X+B$. Each member needs $r_X$. A transfer costs $2r_X$ and credits $r_X$. Under the first split, only a transfer can serve both members. Under the second, a transfer leaves $B-C_0<r_X$ on the high side, so both members can be served only without transfer. The respective correct residual totals are $B-C_0$ and $r_X+B-C_0$. Read the residual before export and account for the next load. A change here is a change of routing on the same pair.

\noindent\textit{Conservation.}  Use integer packet guards, with separate real, disposable, processing and pellet compartments. Count shell work and deletion even after a timeout. With $W$ the total usable work, $M$ total material in conserved units, $I$ actual imports and $E$ exports, the prefix identities are
\begin{align}
 W+E_w &= W(0)+I_w-C_{\rm logic}-C_{\rm chem}-C_{\rm hold}
             -r_X(N_T+N_H+N_L)+W_{\rm rec},\label{d:eq:work}\\
 M+E_m &= M(0)+I_m,\qquad m_j=m_j(0)+\sum_o \Delta_{oj}N_o-m^{\rm dumped}_j.\nonumber
\end{align}
The exchange term sums over real and copied pairs and is absent on $\cat$. Count net transfer loss once, and each actual maintenance payment once. A pellet of usable energy $w_p$ can be credited only after both payments by diverting mechanical work before it thermalises. Require opening work $\le w_p\le W_p<2r_X$ with $W_p$ including compression losses. The net decrement on those two payments is $2r_X-w_p$. Credit only $w_p$ in $W_{\rm rec}$. A later spill exports it and a discharge spends it. In $\cat$ a separate incident share above $I$ pays $W_p$, with no recovery credit. In either case no work returns to the just-scored challenge. Charge other losses exactly once.

Copies use fresh matter. Reaction or quench consumes each test load once. Promotion consumes the spare and apparatus and ejects the incumbent. Erasure, private draws, restoration of scratch, padding and idle power have their own debits. Summing these local increments proves \eqref{d:eq:work} by induction. At every transition require funds and a material position before withdrawal. The identities alone would not ensure that order.

Here $C_{\rm logic}+C_{\rm chem}+C_{\rm hold}$ collects $\sum_o c_o N_o+\sum_a h_a N_a$ with the other non-exchange charges of the path ledger. The exchange term is summed over all real and disposable pairs. On the original ports $W_{\rm rec}=0$.

\noindent\textit{Heat and control costs.}
The costs in \eqref{d:eq:work} are measured in units of usable work. To infer a bath entropy one would also need the constituent energies and chemical potentials of each intake and discharge and the reverse rates of the elementary reactions \citep{physChem}. A lower bound for maintaining a chosen distribution with fixed undriven relaxation links \citep{physRepair} need not apply to a changed barrier or to the law selected by survival. Indeed, symmetric two-state chains with switching probabilities $0<p<1$ all have the same uniform stationary law. Starting in state one, the chain remains there for another $n$ consecutive steps with probability $(1-p)^n$.

The contact energy in an activated rate has a different role from the heat of resetting memory. Reversible logic can preserve the input, copy the output and restore temporary bits \citep{physLandauer,physBennett}. The retained input, eventual erasures and reverse controls have to be included. For example, with initial product state $\rho_S\otimes\tau_B$, Gibbs bath $\tau_B$ and joint unitary evolution, the final state $\rho'$ satisfies the identity of \citet{physFinite}
\[
 \beta Q_B=S(\rho_S)-S(\rho'_S)+I_{\rho'}(S:B)
                    +\KL(\rho'_B\Vert\tau_B).
\]
Here $S$ denotes entropy in nats, $I$ mutual information and $Q_B$ the bath energy increment. This follows by expanding the divergence using $\log\tau_B=-\beta H_B-\log Z_B$ and conserving joint entropy. The decrease $\log 2$ for a complete reset of a fair bit requires the specified initial entropy and restoration of the other degrees of freedom. Biased, correlated and imperfect records require their own balance. Speed, protocol symmetry and the cost of generating an autonomous clock can impose additional restrictions \citep{physFiniteTime,physReliable,physClock}. A scheduled shutter here takes its phase from the drive.

A disposable assay can reject an inferior candidate, as in kinetic proofreading \citep{physProofread}. Its transient binding energy is unavailable as a second credit on separation. Local access and correlations in a detached copy affect the possible work balance \citep{physLocal,physCopy}. A bound on the work that feedback can recover from the controlled system \citep{physFeedback} still leaves the instrument to be powered and restored. In the present construction the operational question is whether a paid observation changes a reachable action and leaves a usable successor.

\subsubsection{What can be inferred from paid tests}\label{d:sec:calib}
Each occupied port must reproduce the observation law used to certify its output. We give the corresponding tests for the clock, the detector and the report register. All guarantees begin before the paid attempts. If the probability of completing the required observations is $s$ and the simultaneous error allowance is $\eta$, the probability of completion with valid bounds is at least $[s-\eta]_+$.

\begin{lem}[Calibration, selection and changes]\label{loc:physics-machines-5302}\label{d:rS21}\label{d:lem:calib}
For each of at most $J_0$ measured cells, let $\bar Z$ be the average of $n$ attained observations in $[0,1]$ starting at a positive integer opportunity index $a$, as in Theorem~\ref{d:rV22}. Order paid opportunities chronologically with a fixed order for ties. For any calendar start, take $a$ to be the index of the first opportunity at or after that time. If no opportunity remains, there is no new sample. Use the actual assay times for drift. Register each cell and the order of reveals in advance, choosing eligibility predictably. Let $\bar p$ average the conditional means given the history just before each reveal, including earlier reveals in the same batch, and completion in that cell. If completion selects the mark, its conditional law must therefore be used. With probability at least $1-\eta$, simultaneously over attained cells, starts and counts,
\[
 |\bar Z-\bar p|\le c_{a,n}=\sqrt{\log(2J_0 a(a+1)n(n+1)/\eta)/(2n)} .
\]
For a single start fixed before sampling, omit $a(a+1)$. To predict a later value add the average physical discrepancy between each conditional mean and the later target. Without a transfer relation, retain the full range.

During a stationary competing-clock calibration use the common exposure of Lemma~\ref{d:rV9}. Count either completion in $N$ only when both channels were enabled immediately before the jump, including both destination and counter guards. Accumulate $A_0$ under exactly this restriction, including eligible time on censored trials. A jump filling a counter counts, but subsequent time and jumps with that channel disabled do not. For $A_0>0$ and $t>0$ the simultaneous enclosure of $\lambda=k_s+b$ is
\[
 \left[\frac{(tN-L)_+}{(e^t-1)A_0},\
       \frac{tN+L}{(1-e^{-t})A_0}\right],\qquad L=\log(2J_0/\alpha),
\]
with error at most $\alpha$ for fixed preselected $t$. At zero exposure, retain the full parameter box. Take an outward enclosure of the union over all counts and exposures compatible with the paid records. To keep every completion when the channels have unequal exposures $A_+,A_-$, apply the interval $I_t$ of Lemma~\ref{d:rV9} to the full count and retain rate pairs with $k_s A_+ + b A_-$ in that interval. Project onto $k_s+b$. Allocate error across methods in advance if both are to be used.

For the report register use Theorem~\ref{d:rV27}. For an exogenous bounded hidden jump generator $A$, augment the live generator by diagonal blocks $Q_e+A_{ee}I$ and off-diagonal blocks $A_{ee'}M_{ee'}$, with actual switch kernel $M$. For a marked live kernel $K_y$ with $\nu K_y\one>0$ the posterior is $\nu K_y/(\nu K_y\one)$, and the denominator is the joint probability of survival and report.
\end{lem}
\begin{proof}\label{loc:physics-machines-5314}
For the attained marks, apply Theorem~\ref{d:rV22} on the range-one scale. For each cell, start and attained count, the two tails together use an error allowance of $2e^{-2nc_{a,n}^2}$. The weights $1/[j(j+1)]$ sum to one over positive integers for each of the two indices. Transfer uses the triangle inequality. For the rate, the common count has compensator $\lambda A_0$ by the two predictable guards. Inverting the two exponential bounds of \eqref{d:vtag:6a} gives the stated interval. With separate exposures the compensators add instead. Timeout followed by quench contributes eligible time and no count. With independent censoring of the unrealised mark, multiply the common-clock rate and mark intervals for $k_s$, charging both errors. Before the first eligible completion use $[0,1]$ for the productive fraction.

For an independently exposed damage coupon, invert both fixed-time Poisson tails to estimate its hazard, allocating half the error allowance to each tail. Use this fixed-exposure interval on complete readout and the full physical range otherwise. Pay separately for repeated inspections. The positive-rate intervals can be narrowed on funded finite paths by first reducing $t$, then taking sufficiently many durations in small open intervals about $1/\lambda$, representative mark fractions and sufficiently fine timer buckets. Each such path has positive mass with positive competing rates and funded reloads. A fixed transfer error remains.

The block generator follows by conditioning on the next jump, retaining killing on the diagonal. Summing over marks, including silence, gives the live propagator. Bayes' formula proves the posterior and induction over observations preserves simultaneous coverage under outward enclosure of all possible prior-parameter pairs. If the denominator lacks a certified positive lower bound, retain the full allowed simplex. If a law may switch at an arbitrary time $t$ within $H$, differentiate $e^{tQ_0}M e^{(H-t)Q_1}$ to bound the error from a time grid of spacing $h$ by $h\|Q_0M-MQ_1\|_\infty/2$. Here the mesh includes both endpoints and the nearest grid time is within $h/2$. Integrate the derivative between these times and apply row-sum contraction on both sides. Enclose all reachable switches when the switching law is unspecified. Silence from the detector alone does not justify reusing a table calibrated under stationarity.
\end{proof}

\noindent\textit{Finite detection and replacement of evidence.} 
Use Theorems~\ref{d:rV23} and~\ref{d:rV24} on the detector. For $J_0$ cells, use a stationary paid baseline of $n_0$ marks and at most $T_s$ checks across all cells, each on a sliding window of length $n$. The simultaneous radii for the baseline and the checks are $r_0=\sqrt{\log(2J_0/\eta_0)/(2n_0)}$, $b_n=\sqrt{\log(2T_s/\eta_d)/(2n)}$ by the same two-tail calculation for scheduled potential windows. Use a fixed round-robin order and the full registered counts. A partial window gives no certificate at this radius. Charge the possibility of interruption separately. Trigger when the window mean is further than $b_n$ from the baseline interval. The error under persistence is at most $\eta_0+\eta_d$. On the coverage event, a persistent change exceeding $2(r_0+b_n)$ triggers detection by the end of a full new window because the mean lies more than $b_n$ from the baseline interval even after allowing for both estimation errors. Couple to the paid schedule deferring action up to detection. Subtract the error allowances from the probability of surviving long enough to complete the baseline and that window by the deadline.

Flag stale predictions and pay for erasure. Preserve protected records until the separate release decision. For new paid bundle intervals with statistical radius $c$ and transfer allowance $\beta_i$, a true gap $>4c+2(\beta_i+\beta_0)$ suffices for strict interval separation by endpoint subtraction. Include floors and first passage through the new calibration. For the tracking rule of Theorem~\ref{d:rV28} with two modes and certified mean gap $\Delta_0>0$, classifying at the midpoint between the certified intervals on a complete block of $n$ independently prepared marks under the no-switch law costs error at most $a_s W_s+e^{-n\Delta_0^2/2}$ in addition to calibration error if the switch hazard is bounded by $a_s$ and block time by $W_s$. Abstain if the certified separation fails. Couple to no switch and use the one-sided deviation at half the gap. Sum block errors, charging shared calibration once. This does not guarantee rapid tracking of arbitrary changes.

\noindent\textit{A paid prediction may replace a trial.} 
A map computed only from acquired history and independent randomness cannot separate two challenges with identical history laws, by conditioning. With simultaneous error $\epsilon$ an estimated maximiser loses at most $2\epsilon$ against the best true value by subtracting errors at the two arguments. For the paid cue test of Theorem~\ref{d:rV31} in the example of Section~\ref{d:sec:race}, add two observable cues in unknown bijection to the signs. For $n$ paid records per cue, the two mean deviations bound the joint probability of completed acquisition and an incorrect ordering by $4e^{-n(u_1-u_0)^2/2}$. With both strict action gaps, the correct map has per-use value $e^{-h_T\tau_m}(\alpha_0+\alpha_1)F(k_H,h_P,t_P)/2$ for a read time $\tau_m<\tau$. It strictly exceeds the single-probe value by conditioning on the two positive-probability mistakes. For independent regenerative challenges multiply its $r$th power by the funded acquisition probability less the error, clipped at zero. Work saving also requires $C_A+r c_m<r c_p$ for acquisition, read and retest prices. With full state dependence use the ordered acquisition and return kernels. An equivalent paid reflex with the same map has identical value.

\noindent\textit{Threat and surprisal can differ.} 
Apply Proposition~\ref{d:rV42} and Theorem~\ref{d:rV43} to the damage counter and coupon port. With $m$ damage units left, loss at the $m$th impact and Poisson impacts of mean $\mu$, remaining expected margin is $\E(m-N)_+$ and survival $\Pr(N<m)$. Both decrease to zero, the latter with derivative $-e^{-\mu}\mu^{m-1}/(m-1)!$. A real intervention after delay $\tau$ reduces this risk whenever its upper integrated intensity is below the lower baseline intensity, assuming no additional side effects. A frequent cue may signal a rate change through a coupon probability $1-e^{-\lambda t}$. Independent fair bits have zero contrast. For the registered number of completed protected marks per wire and bit value, a gap larger than four simultaneous radii identifies the cue on coverage. Interruption before that count can prevent identification. No claim follows for correlated distractors.

Use the shield comparison of Propositions~\ref{d:rV25}, \ref{d:rV49} and~\ref{d:rV50}. The two arms share prior paid calibration of both damage rates, shielded damage, installation risk and throughput. These tests are independent of the present hidden draw. Charge the evaluation, the fresh diagnostic and the branch actually taken, including fallback. Use the posterior given survival through evaluation, the remaining horizon and outward intervals for both programs. Reject an unresolved comparison. For a shield with rate multiplier $0<\rho<1$, latency $0\le\tau<H$ and integrated installation hazard $\gamma$, one-hit values $e^{-\lambda H}$ and $e^{-\gamma-\lambda(\tau+\rho(H-\tau))}$ reverse preference across two rates if $(1-\rho)(H-\tau)\lambda_L<\gamma<(1-\rho)(H-\tau)\lambda_H$. For delays of at least $H$ there is no protected exposure within the horizon. If survival is the only observation before action, delaying installation cannot improve the outcome at either rate. Any such policy along a live path is a mixture of waiting times and no action. The informed gain is the smaller prior-weighted strict action gap. Choose a paid evaluation and observation delay $\delta<H-\tau$ such that $2\lambda_H\delta$ plus the total error allowance, including noncompletion, is below this gain. By concentration and positive slack, a finite parallel array of independent protected coupons and sufficiently fast paid reads achieve this at fixed short positive exposure. Use the complete scheduled block for the fixed-count bound and fund every branch from the declared reserve. The two delay losses bound extra unshielded exposure and failure while computing. A further switch rate $\le a_s$ changes either policy's value by at most $a_s H$ by coupling. Under the stated action and observation restrictions, the strict preference therefore persists on an open set with a small positive switching rate.

\noindent\textit{Separating means, evidence and pathwise safety.} 
At a fixed posterior, the derivative of a physical margin $\nu e^{H Q(\theta)}v$ is
$\nu\int_0^H e^{tQ}(\partial Q)e^{(H-t)Q}\,dt\,v$ by differentiating the finite forward equation. For the survival test of Theorem~\ref{d:rV41} use the killed generator with exits retained in the diagonal. Then $\nu e^{H Q_{\rm live}}\one$ measures survival throughout the horizon. For fixed-step rates an initial TV error plus $H$ times the maximum absolute row-sum error bounds the survival error by telescoping the propagators. Add each action-specific charge and latency. Uniformisation at rate $r$ with $P=I+Q/r$ and truncation at $N$ adds at most the Poisson tail, bounded by $(rH)^{N+1}/[(N+1)!(1-rH/(N+2))]$ for $N+2>rH$ by the ratio of successive terms. Pay for every rational enclosure and every evaluation. A larger mean alone cannot give this survival comparison. For example, with failure value $-1$, a sure live value $.1$ has smaller mean than a live value one with probability $.8$ and failure otherwise.

For response increments, a measured $\widehat J$ with operator error $\epsilon$ and a step $\|d\|\le r$ with $\widehat J d\ge\gamma\one$ imply a true component improvement of at least $\gamma-\epsilon r-Lr^2/2-\Omega_i$, by Taylor's theorem with gradient Lipschitz bound $L$. Here $\Omega_i$ is the fixed-state endpoint mean minus its actual post-charge, post-shield mean. Likewise an AFM surrogate gain lower bound $c\,\widehat\Delta$ with endpoint errors $\epsilon_L$ implies physical gain at least $c\,\widehat\Delta-2\epsilon_L-\Omega_L$ for actual additional loss $\Omega_L$. When this lower bound is nonnegative, dividing it by $\widehat\Delta+2\epsilon_L$ gives a lower bound on the true gain fraction when $\widehat\Delta>2\epsilon_L$. Each is a subtraction of endpoint errors. Finite protection tolerance grows by at most twice the endpoint error.

For any measured-row sketch with covariance error $D$ relative to $\widehat J=J+E$, its error relative to $J$ is at most $D+2\|J\|\|E\|+\|E\|^2$ by expansion. The Frequent Directions rank-tail bound \citep{adaptFD} can supply $D$. The construction below preserves the span of the protected rows exactly. A sensor cache does not automatically enter the protected registry. Importance computed with a squared projected gradient is invariant under gradient reversal, which explains why signed evidence is required for the release used here.

\subsection{Implementing the learning process on the assembled device}\label{d:sec:learning}
Use the two-position physical register $\theta=(x_1,y_1)=(0,s)$ with installed detent $s=\pm1$. The physical sign $s_e$ is hidden. Each ready boundary has a fresh fair orientation, independent of all retained data, with an additional symmetric switch clock of small positive rate $\alpha_s$ in a frame. When testing a fixed branch we use its no-extra-switch potential experiment and account for changes explicitly. A split in $\ex$ is sampled at loading. Both systems use the same list of raw codes. The controller receives no table of body bit strings, no branch label and no identifier for the system. Physical guards prevent infeasible commands from executing.

\begin{thm}[Conditional transfer under the physical calibration hypotheses]\label{loc:physics-machines-5346}\label{d:rS22}\label{d:th:paid}
Assume the hypotheses of \eqref{d:vtag:37}--\eqref{d:vtag:50}. Fix the report tolerance, lifetime error allowance $\eta>0$ and deterministic certification horizon $r_0$. With the prices, isolation, timing and certainty margins specified below there are finite budgets and a fixed instruction machine in Lemma~\ref{d:lem:assemble} such that on a working material entry it reaches covered commissioning with probability $p_A>.995$. From any such returned start the substochastic kernels $K_0,K_1$ of a correctly retained or changed organisation on a stay or reversal satisfy
\begin{equation}\label{d:eq:k}
 K_b\one\ge l_i\one,\qquad l_\cat=.79,\quad l_\ex=.91,
 \qquad \nu_A K_{b_1}\cdots K_{b_r}\one\ge p_A l_i^r
\end{equation}
for the actual covered commissioning row $\nu_A$ of mass $p_A$. A reversal includes a protected change, physical delivery and service, disposal, fresh route admission and funded restoration of the original working boundary. This excludes an extra upstream stock gate, which is treated separately. The error budget covers reached trials over the physical lifetime. The fixed test levels have the stated finite sum through $r_0$. The kernel bounds hold for each finite $r$.
\end{thm}
\begin{proof}\label{loc:physics-machines-5354}
A paid test copy used in an earlier calibration frame can reproduce the signed contacts, input law, distribution of switch times, conditional control exposure, debits and guard order of the deployed program. It has an isolated terminal outlet and its own material, loss sites and clocks. It cannot deliver service. Use sequential copies on the same input in a diagnostic block and fresh independent frames for evaluating a whole decision program. A physical readiness bit is distinct from an assay result. A test member lost during a scored exposure scores zero survival. A missing preparation never scores a success.
The required diagnostic and update have been constructed in Sections~\ref{d:V:sec:joint-observation}--\ref{d:V:sec:joint-funding}. We identify the interfaces needed by the physically assembled machine. In $\theta=(x_1,y_1)$ the first coordinate $x_1$ controls the first repair in $\cat$ or protection in $\ex$, and $y_1$ selects one of two detents. Write $U$ for urgency. All measurement ports use the paid contacts described after Lemma~\ref{d:lem:assemble}.

\noindent\textit{Discovery of the coordinates.}  Enumerate raw maps on bounded input words in fixed order. With alphabet $\mathcal Z$, history length $h_0$ and commands $\mathcal U$ there are $|\mathcal U|^{|\mathcal Z|^{h_0}}$ maps. Count every map, even when some restrictions coincide. Test intact and ablated arms, both permutations of trial order, both detents and each legal intervention. The four live margins are
\[
 v=\big((w+1)/(W+2),\ \Ind{c\ {\rm operative}},\ (2-d_1)/2,\ (2-d_2)/2\big),
\]
with the group reading on $\ex$, and $-\one$ on failure. On otherwise identical preparations the one-packet perturbation below cap changes the normalised work reading $(1+v_w)/2$ by $1/[2(W+2)]$. One impact at either cleared site changes that site's normalised reading by $-1/4$. The intervention address distinguishes the two. The remaining port and a separate global survival monitor complete the identification. This uses exact guarded integer readings before the irreversible choice. With noise, require intervals resolving each of the twelve comparisons and pay their additional sample cost. None of the large-$W$ estimates assumes that fixed absolute accuracy can resolve $1/W$.

At $\cat$ use two compulsory repair races of rates $50+x_1,4+s_e y_1$ against rate one for time two, with constructor survival $C_R>.999$ and each debit $(W+2)/1000$. With $R_j=f(j,1,2)$, substitution gives
\begin{equation}\label{d:eq:repair}
 .815<R_{50}R_5<.819,\qquad R_{50}R_3<.737,\qquad C_R(R_5-R_3)>.080 .
\end{equation}
Indeed $R_j=j(1-e^{-2(j+1)})/(j+1)$ and $e^{-8}<.00034$. Choose matched conversion above $.999$ and both low conversion and low strain at the strobe in $(.00035,.00045)$. Use equal positive windows, choose the rates first at zero relaxation by continuity from zero to one, then small positive relaxation and rapid motion. With a fixed tip the better of the two repair settings has average advantage $C_RR_{50}(V_H-V_L)(R_5-R_3)/2>.040$ by adding the two opposite loads. Two arm discrepancies below $.002$ each and errors below $.005$ each suffice to learn the polarity before protection.

In $\ex$ the fresh prior assigns probability $1/2$ to each hidden orientation. At a common exposure each detent therefore has the same mean survival, $R(.95+.05)/2=R/2$, so start at the installed position. Set $p(y_1)=(1+19^{-y_1})^{-1}$. The routing race has rates $10p,10(1-p)$ with a unit deadline. If the holding hazard is $\mu_0e^{-x_1}$ and $t$ is the charged latency preceding the race, the completion factor is
\[
 R(x_1;t)=e^{-\mu_0 e^{-x_1}(t+1)}(1-e^{-10}).
\]
Choose $R(0;t)>.998$ and $0<R'/R<.0012$ there. The guards in \eqref{d:eq:x} determine which action is required. Conditional on a completed race, the matched detent chooses it with probability $.95$ and the other detent with probability $.05$.

The stable fixture $P$ has the second latch satisfied in $\cat$, or enough extra low-side packets on an isolated $\ex$ copy for either action to pass. In the latter use $(3r_X+B,r_X)$ before the prefix, adding $r_X$ low-side packets to the first split. This uses exactly $W_X$ and permits both actions for $C_0\le K$. The total rate stays ten. Disconnecting protection removes the first repair or exposes an independent rate-two loss for at least one unit. The stable survival contrast exceeds $.85$. The response of this fixture to the second coordinate is identically zero by the disabled contact or common clock and equal feasibility. This conclusion requires the structural clock law and the measured dry interventions. A small fitted coefficient alone could not give it.

The derivative of twice the survival probability with respect to the first coordinate is strictly positive, $2C_R R'_{50}$ or $2R'$. In the route fixture $V$ the first latch is served or the ordinary split is used. Interchanging detents gives intact-minus-other survival $d=C_R(R_5-R_3)$ or $.90 R$ at match and $-d$ at mismatch, with a nonzero second slope. The measured effects, tests of both columns and independent rank check identify the two fixtures under any permutation. These names are used only in the proof.

\noindent\textit{Screening a proposed record.}  Apply Theorem~\ref{d:rV44} and \eqref{d:vtag:32d} at the paired survival port. For a bounded observation with range of length $a$, the centred log moment generating function and its first derivative both vanish at zero. Its second derivative is a tilted variance at most $a^2/4$ by comparison to the midpoint. Integrating twice gives the bound $\lambda^2 a^2/8$ also conditionally. Let $\bar D_n$ be the mean of $n$ paired differences in $[-1,1]$, oriented towards the proposed benefit. At admission error level $\eta_A$ require
\begin{equation}\label{d:eq:test}
 \bar D_n-\sqrt{2\log(2R_0n(n+1)/\eta_A)/n}-\bar\beta_n>0 .
\end{equation}
Here $R_0$ includes the raw multiplicity and all applicable addresses. $\bar\beta_n$ bounds the mean discrepancy including both arms in the same scale. Multiply the conditional exponentials and stop at the $n$th completion. An incomplete pair leaves sum and count unchanged and a fatal interruption can kill the process. This argument uses the \emph{conditional-on-completion} mean for a retained pair. A bound on the unselected mean alone would fail. In our fixed-branch proof one may instead require every scheduled pair to be complete, use unconditional potential pairs, and bound a false complete certification by the unconditional deviation event. Preparation clocks are separate from scored endpoint clocks. Any informative censoring elsewhere requires the conditional transfer bound or the latter complete-block construction. Optimising the exponential gives $2e^{-nz^2/2}$ at radius $z$. Summing over counts and addresses gives $\eta_A$.

On a separate batch, fit privately by comparing the survival loss of the current output with that of the disconnected output or the output at the other detent. Only a winning current vector can proceed. Freeze the entire fitted vector and shield. Let $\bar L_m$ be the average of $m$ \emph{later} losses $L=1-Y_{\rm surv}$ at a registered count. Use the frozen-candidate test \eqref{d:vtag:46} of Theorem~\ref{d:rV77}. At validation error level $\alpha_v$, require the upper confidence bound for the expected loss to satisfy
\[
 \bar L_m+\sqrt{\log(\pi^2m^2/(6\alpha_v))/(2m)}<.20 .
\]
The same bound for range one allocates $6\alpha_v/(\pi^2 m^2)$ at $m$. Conditional on candidate selection, this covers all eligible counts. In the complete-block implementation reject any incomplete batch. Count death during scored exposure as loss one. Use one perfect-square final batch, fresh validation references, immediate commit with zero gap, and a separate staleness level with no intervening outcome. Matched fixture risks are below $.18$ ($R_5 C_R>.82$). The mismatched route risks exceed $.24$ and $.94$ respectively. Take both validation radius and tail deviation below $.009$ and twice the sum of effect radius and allowance below $.07$. These give positive slack at match in both screens. Reject the candidate and pay for erasure if any check fails, including the requirements for a nonzero row, capacity and authorisation. A prior test cannot validate a new route across an independent load.

\noindent\textit{Diagnosis on the assembled device.}
Use Lemma~\ref{d:V:lem:block} with $B'=1$ for an opposite draw and $\epsilon=\min(\epsilon_{\rm requested}/2,10^{-7})$. Indeed the fair success ceiling $(R_5+R_3)/2$ or $1/2$ and the stable risk below $.04$ put only $V$ above the $.185$ threshold in the \hyperref[d:release:eligibility]{release-assay eligibility rule} at error $.004$. Close the previous episode at cost, keeping the segment protected during diagnosis. On a fixed draw, randomised pairs have mean \eqref{d:vtag:41}. The traces use gains $2^{-(k+1)}$ on their respective scales. Take $\bar\beta\le1/256$ covering paired transfer error and the count in \eqref{d:vtag:26b} with $\delta=1/16$, $\alpha_j=\alpha_{\rm rel}$ and $2e^{-n(.080-1/24)^2/2}<\epsilon/8$. Thus the stopped half-normal mixture \eqref{d:vtag:26a} bounds false release under the fixed null. At the final high threshold the exponent on $[\delta/4,\delta/2]$ is at least $3n\delta^2/32$, allowing a factor two in the lower enclosure.

For the finite set of scores, complete the square and enclose the Gaussian integral by upper and lower sums with tail at $a>0$ bounded by $e^{-a^2/2}/a$. Once the index exceeds twice the magnitude of the argument, bound the tail of the exponential series geometrically. Round outward and reject ambiguity. Implement \eqref{d:vtag:42} with grace, socket check where required, equal time, work, volume and scratch on both lines, no access to the latches or disposal bus before commitment. Incomplete attempts that leave the system alive contribute to the silent report with their actual state. With the physical losses charged below, including all extra switches, \eqref{d:vtag:40} becomes
\begin{equation}\label{d:eq:strobe}
 \Pr(\text{dead before report or }Y\ne b\mid B'=b)\le\epsilon,\quad
 \Pr(B'\ne y\mid\text{live},Y=y)\le\epsilon/(1-\epsilon).
\end{equation}
The posterior bound uses the fair prior. A rival that sees an interruption has a different observation law.

\noindent\textit{Calibration of the response table.}  Evaluate forced programs on earlier, paid calibration frames before allowing the selector to rely on them. For each installed position, requested action and report cell take direct joint statistics for $J=\Ind{\text{live},Y=y}$ and $JZ$, $|Z|\le1$. Assign zero to pre-report losses in both joint statistics. Keep failures after the report at survival zero and all margins $-1$. Bound genuinely missing terminal marks by their full range. Include the measured prefix and both tested programs, with the same contact permutations, holds and deadlines as on deployment. No label identifying a hidden sign enters this estimator. If needed, use a second independent comparison block on the calibration copy for a tag, accounting for its own miss and change probabilities. Use the actual mixture for a reported cell even when the ratio is very accurate.

If both joint estimates have error at most $\xi$ and $\E J\ge p>\xi$, subtraction bounds the ratio error by $2\xi/(p-\xi)$, using $|\E JZ|\le\E J$. Use $p=.25$ for the two report cells by \eqref{d:eq:strobe}, or the actual lower mass for a smaller cell. With $u$ indexing the cause and position of the first incomplete operation ($u=0$ if all operations finish), the correct numerator on a live low report is $\sum_u\nu K_{0,u}P_{\rm keep}v_k$, with terminal failure value restored. The denominator is $\sum_u\nu K_{0,u}\one$. Here $K_{0,u}$ includes actual elapsed charges and residual material. Computing the ratio only on $u=0$ would change the authorisation.

To apply the paired transfer bound of Lemma~\ref{d:rV14} to a shadow exposure, compare its starting distribution, transient generators $Q$ and deadline maps $U_j$ on the same augmented state, including the cemetery. Write $s$ and $p$ for the staged and deployed systems, with initial laws $\nu_s,\nu_p$ and common horizon $H$. For an endpoint in $[0,1]$ the error is bounded by
\[
 \|\nu_s-\nu_p\|_{\TV}+\tfrac12\int_0^H\|Q_s-Q_p\|_\infty\dd t+
                  \tfrac12\sum_j\|U_{s,j}-U_{p,j}\|_\infty
\]
with maximum absolute row sum. Differentiate the product of a forward propagator up to $t$ and the other propagator from $t$, and integrate. Stochastic factors contract row variation. Telescope the remaining deadline maps. This proves the bound, doubled on the signed scale and added over the two arms. Identical physical experiments have zero such discrepancy. When comparing fixed and switched laws, include the probability $q_s=1-e^{-\alpha_s D}$ of an extra jump in \emph{each} applicable experiment, before ratio inversion and on the correct observation scale.

Even if a jump is rare under the prior, observing a rare prefix can make it likely. Restrict release and admission histories to actual binary lottery outcomes, validity bits, private bits and the padded clocks. Do not feed forced route indicators, real-valued timing or a separate high-side meter into these histories. Every eligible prefix has positive no-jump likelihood. Reproduce its binary marks with an interior detent lottery or with repair and conversion clocks of positive rate. Both outcomes occur in the corresponding nondegenerate trials, in either orientation. Stable deterministic restrictions are common. A required live catalytic seat or successful demand has positive likelihood on either input. In $\ex$ route readmission is before the final demand. Missing required receipts end the certification.

Take the minimum $\rho_*>0$ of the resulting no-jump prefix probabilities over the finite list, or multiply lower bounds including the least relevant prior. Integrate over assembly completions, without requiring any one long word. The posterior jump probability is bounded by $q_s/[(1-q_s)\rho_*]$. Include it in the allowances for the affected scores. This construction uses the sign held within a block and fresh input at a new frame. It gives no such result for an arbitrary change process.

The quantitative sensitivity check can be made without differentiating a sampled path. For $Q_a=Q_0+aB$ with fixed $B$ independent of the intervened coordinate and contraction through all common deadlines, put $e=aD\|B\|_\infty$, $G_1=D\sup\|\partial Q_0\|_\infty$. The propagator discrepancy is at most $e$. Its derivative discrepancy is at most $eG_1$ by subtracting the derivative integrals on each side of the insertion at time $t$ and integrating $t+(D-t)$. The individual derivative is bounded by $G_1$. With an event numerator $0\le N\le P$, $P_0\ge p>2e$ and parameter-independent boundary maps this gives errors for $Z=N/P$ and $Z'$ bounded by $4e/p$ and $4eG_1/p+12eG_1/p^2$. Substitute $Z'=(N'-ZP')/P$ and $P_a\ge p/2$. Add the actual derivative of any varying boundary maps separately. Halving a mark range or changing its normalisation changes the corresponding bounds.

A prepared copy has its own disposable state. Under the working old duty and the fixed input, use sequential preparations, with one active comparison at a time. Latch a forced outcome, dispose of the shell and run a further independent tag comparison in the same frame when a latent match is needed. Its sign error is bounded by the paired deviation, plus switch and missing-result mass. Matched independent prefix hazards can be run on separate timed shells, since their joint survival is the product conditional on the fixed input. A calibration copy cannot put its own score into the live record. This keeps the number of shells finite without requiring the entire testing apparatus to test itself recursively.

For each of four endpoints measure both parameter columns by central differences after the conditioning report. For row $k$ and parameter $j$, let $h$ be the step on either side, $r_m$ the normalised sampling radius, $\beta^\pm_{kj}$ the transfer error bounds on the signed scale at those settings and $M_k$ the third derivative bound. Then
\begin{equation}\label{d:eq:jac}
 |\widehat J_{kj}-J_{kj}|\le 2r_m/h+(\beta^+_{kj}+\beta^-_{kj})/(2h)+M_kh^2/6 .
\end{equation}
Subtracting the signed errors and applying Taylor's theorem gives this bound. On each finite clock interval $\partial e^{tQ}=\int_0^t e^{sQ}(\partial Q)e^{(t-s)Q}\dd s$ by the same propagator calculation. Iteration and bounded derivatives on the compact perturbation set supply the finite constants. The posterior does not change under a perturbation made after its measurement. A fixed bias divided by $h$ cannot be repaired by increasing $m$ alone.

\noindent\textit{Applying the funded update.}
The commissioning table must supply the inputs of Theorem~\ref{d:V:thm:step}. Set $q_k=[v_k-\underline F_{0,k}]_+$, $U=1-\underline S_0$ and $\omega_k=Uq_k/\sum_iq_i$ after evaluation, taking zero weights at zero sum. Freeze these weights in the affine forecast, so $\widehat g=-\widehat J\tr\omega$. Here $U$ is the theorem's $u$. In $\cat$ disable rapid refill and start full with both damage stocks at one. A repair spends its work fraction and gains $1/2$ in its margin. Either lethal clock or constructor loss gives $-\one$. With $m_W=(W+1)/(W+2)$ these are the increments in \eqref{d:vtag:43}, including the strict clipping $50/2>3+3d_C/2$. In $\ex$ use the terminal exposure. The endpoint mean $-1+R q_e(1+v^{\rm alive}_{e,k})$ with $q_e=p$ or $1-p$ gives the two weighted sums in \eqref{d:vtag:44}. The old route has success at most $.055$ on the high line, so every shortfall is positive.

In both cases $p_*>.995$. For total shortfall error $e$ and a shortfall sum bounded below by $a>2e$, the normalised shortfall vector has error at most $4e/a$ in the one-norm. Include the urgency error as in \eqref{d:vtag:32an}, then apply \eqref{d:vtag:32anp} with the weighted errors in \eqref{d:eq:jac}. Require the total gradient error in each coordinate to be less than a tenth of the smaller strict slope magnitude. The first certified exposure in the registered scan of Lemma~\ref{d:V:lem:funded} then gives \eqref{d:vtag:45} using only paid measurements.

\noindent\textit{Protection and delivery.}
Freeze distinct unit signatures, assignment radius $1/4$, one rank policy chosen in advance, every normalised evidence row and one vacant sketch row, without Gram shrinkage. Positive importance on the first axis and on the route with nonzero second coordinate gives rank two. Silence preserves both directions. Only certified release, grace and erasure on the high line leave the first axis alone. This is precisely the projector and common comparator state of \eqref{d:vtag:47}. Hence the update is $(0,-2s)$, with base gain fraction above $.99$ and full comparator gain at the current output. The affine remainder vanishes. The global physical curvature bound can remain positive.

Use the theorem's four separated addresses and three residual slots. The stable correction $s'_P=s_P-d$ and current correction $s'_c=s_c+d^0-d$ preserve the entire stable vector and reproduce the full current comparator. The actuator sees the base alone. Remove the current node only after service with no outstanding claim. Readmit the route at zero residual only after fresh validation on the deployed vector. The same coefficient bound of three applies.

For stored stable row $\widehat b(1,0)$ compute $\chi=\min(1,\widehat b^2\widehat g_1^2/(1+\|\widehat g\|^2))>0$ and update each continuing trace $z\gets(1-\rho)z+\rho\chi$ with its registered gain. Evaluate the blocked fraction and frontier loss of the single policy, whose normalised weight is one. Carry the stable traces forward. The signed traces, policy and actual evidence bank are kept even though the single eligible context and the exact spans determine this routing. Stage and compare before changing the live bank. On rejection, restore the saved private randomness wherever the transaction requires it, preserving actual debits and attempt counters. A new diagnostic acquires fresh bits on its own clock. No record fit overlaps a deployed write.

\noindent\textit{A separate check of survival.} Starting from distribution $\nu$, let $K_{E,o}$ describe the time $t$ and state at which evaluation $E$ produces report $o$. The selected procedure $\Phi(o)$ takes a further time $u$ and yields $y$, with kernel $K_{\Phi(o),y}^{H-t}$. The final action $a(y)$ must supply service for the time left before deadline $H$. Combining its transition law $P_{a(y)}$ with the two preceding kernels gives the total survival probability
\[
 \sum_{o,y}\int_{t+u\le H}\nu K_{E,o}(\dd t)K_{\Phi(o),y}^{H-t}(\dd u)
                      P_{a(y)}(H-t-u)\one .
\]
This follows by conditioning twice at actual receipt times. Include live timeouts and fallback as leaves, and lost mass as zero. Charge all evaluated arguments. A change is admissible only if its lower survival bound exceeds the upper baseline bound and the lower bounds on all four mean margins are nonnegative. At allocation, choose the first program maximising the lower bound among those with every reachable leaf authorised and a lower bound above the direct upper bound. Otherwise take the paid fallback. Measure forced versions of each candidate first on other frames. This avoids training a policy on the assumption that it will be accepted.

The response and clock bounds above realise the two conditional comparisons of Theorem~\ref{d:V:thm:step}. For $\cat$ the matched product $.995^2(.999)(.815)>.80$ exceeds the bounds for promotion alone ($<.742$) and the old tip ($<.006$). Debit below $.1(W+2)$ gives live margins above $.85$, hence means above $.48$. On silence, the matched bound for retaining the incumbent also exceeds $.80$. To apply the coupling in that proof we require at least $.00035-3\cdot10^{-6}$ mass on a stay with a wrong spare, complete low report and operative pulse. With live low mass at most $(1+10^{-6})/2$, the fair prior leaves over $.00030$ conditionally. The probability of completing the displacement exceeds $.99$ and the same two commands address every ready contact. Thus the loss exceeds $.00022$ even with fallback. Require errors below $.00004$ per arm. A sensor selecting a subset would change the comparison. In $\ex$ the matched product $.995(.998)(.95)>.943$ competes with at most $.055$. By \eqref{d:eq:x} the smallest live work margin is at least $(K+3)/(10K+16)>.1$. When survival exceeds $.93$, every mean exceeds $.023$, including under the routing lottery.

The terminal directional check is distinct from the short forecast. At fixed successful debits a branch mean is $-1+(1+v^{\rm alive})S$. In $\cat$ differentiate $f(j,1,2)$ on $[3,5]$. Its derivative is at least $(1-e^{-8})/36$ and at most $1/16+2e^{-8}$ there. After delivery of a change on the high line, the correct sign has probability above $.995$ apart from the prescribed small physical losses. The opposite contribution, even with endpoint weight two and the larger derivative, is smaller than the positive one with weight one. Movement errors occur before the test of $y_1$ and their subsequent derivatives have the same uniform bounds. In $\ex$ use $p'>0$ on $[-1,1]$ and weights in $[1,2]$. Thus terminal derivatives along $d$ have a strictly positive common minimum after the small errors. For $j$ equal checking segments the sum of quadratic allowances is at most $L_F\|d\|^2/(2j)$ for curvature bound $L_F$. Choose $j$ large and \eqref{d:eq:jac} sufficiently tight. Charge real endpoint overhead once. No intermediate detent is deployed.

With the independent extra port of \eqref{d:vtag:60}, multiply the prefix kernel by the exposure survival probability, which lies in $(.84,.86)$ for further terminal material tests and exceeds $1-\epsilon/128$ for a stored read. Both alternatives retain the diagnostic. Additional testing has upper bounds $.86(.819)+.001<.706$ and $.86$. Without current information, averaging over the two loads gives a probability below $.51$ even for the best complete fixed setting under this prior. The lower probabilities in \eqref{d:eq:k} include the evaluation. Thus widths below $.004$ certify the stored program at allocation and the required physical floors. This comparison concerns these actual programs with the extra port. A rival that omits that port need not have this upper bound. With acquisition cost $C_A$, per-use read cost $c_m<c_p$ for the repeated trial price $c_p$, a sufficient condition for the crossover in both the budgets for the funded horizon and the probability bounds is
\[
 t>\max\{C_A/(c_p-c_m),\,\log(1/p_A)/\log(l_i/u_i)\},\qquad
 (u_\cat,u_\ex)=(.706,.86),
\]
by subtracting budgets and dividing $p_A l_i^t$ by $u_i^t$. Expected expenditure on early failures is given by \eqref{d:eq:charge}.

\phantomsection\label{d:sub:choices}

\noindent\textit{Simultaneous choices and charges.}  Use a per-interface $\eta'<\min(\eta/2,.001)$. Let $\bar s=1-\epsilon/256$, and arrange a compulsory integrated holding hazard in $(\epsilon/128,\epsilon/64)$ before the report. Allocate $\eta'/4$ to initialisation and at most
\[
 b_*=\min\{\eta'(1-\bar s)/4,\epsilon/32,\eta'/(8r_0)\}
\]
per called frame for $r_0\ge1$. Split among all release, admission, fit, validation, staleness, enclosure, arithmetic and change errors before observing outcomes. In bounding the first error, the compulsory exposures of the preceding calls limit the probability of reaching call $j$ to $\bar s^{j-1}$. The sum is at most $\eta'/4+b_* /(1-\bar s)$. Intervals with no call supply no evidence. This proof works for random termination with fixed levels, without asserting a summable deterministic allocation on an immortal stream or conditioning a confidence claim on long survival.

First set the diagnostic count, effect tolerances, fixed forecast exposure and validation counts. Use compact strict bands for the response parameters. For a target column error $\delta_J$ in \eqref{d:eq:jac}, choose $h$ with $M_k h^2/6<\delta_J/4$. Require $\beta^+_{kj}+\beta^-_{kj}<h\delta_J/2$, then take $2r_m/h<\delta_J/2$. Approximate all measured quantities with total propagated errors smaller than the indicated gaps. For the exchange route rows use the unit test with $2Rp'(\pm1)>.27$. Take a first duration $T>2$ adequate for the recurring checks and a second $T$ for the update and readmission. Choose $\mu_0 T\in(\epsilon/128,\epsilon/64)$.

The first interval of length $T$ accounts for the holding exposure. Only the remaining latency belongs in the post-report $R$. Its first slope is small but strictly positive. Measure the stable slope and all full-program responses during separate old-duty calibration \emph{after} fixing $T$. The recurring decision uses these tables. There is no need to remeasure a shrinking slope within the decision deadline. In $\cat$ re-admission follows service and regrowth. In $\ex$ it follows the AFM endpoint and precedes final maintenance. A rejection cannot change a latched command.

For $J_0$ preparation groups of at most $m$ sequential required jumps in time $t$ choose $\lambda t/m>\log(2J_0m/z)$. Split each window into $m$ parts. The chance of a required miss is below $z/2$ by the exponential tail and union bound. Take other unwanted integrated hazards together below $z/2$. Apply this to preparatory steps only. Actual scored races retain their probabilities. In \eqref{d:eq:strobe} the concentration miss is below $\epsilon/8$, the holding miss below $\epsilon/64$. Allocate below $\epsilon/8$ each to aggregate preparations, socket and strain losses on the intended high input, private draws and other pre-report hazards, and extra switches. Take smaller subshares as needed for the silent comparison. Choose the positive extra-switch rate last for the longest applicable duration, including through the prefix correction by $\rho_*$ and the division by $h$. A switched calibration uses the stationary joint law. A changed law would require remeasurement or an invalidation guard.

\emph{Implementation cost.} The registered action list, addresses, rational tolerances, multiplexing and bounded loops above give a finite control description independent of molecular length $L$. This includes both extra-trial and direct options, the interventions of \eqref{d:vtag:62}--\eqref{d:vtag:64} on their own priors and guards, and failure branches. The code need only manipulate words. A tape implementation uses carry for addition, shift and add for multiplication, successive shift and subtraction for division, bisection and outward sums for the fixed nonlinear bounds. It enumerates the maps in \eqref{d:vtag:32dp} in raw code order, compares intervals, freezes vector and reference words by copying them to a protected bank, and switches the live bank only at a guarded commit. A paid scratch copy saves the touched state, random bits and activation mask. Source fits, rejections and cleanups therefore have the same ordering as in the protected transaction. No circuit evaluates all latent $W$-state kernels at run time. The measured joint scalars suffice. The raw alphabet is fixed before counter precision is chosen.

At fixed accuracy, let $l_W=1+\lceil\log_2(2+\max(W_C,W_X))\rceil$. Bound the number of bits by summing the widths of both record blocks, the candidate and rollback copies, the four rows, three vector nodes, program descriptors, signature, trace, estimate, latch and counter banks and the maximum simultaneous intermediate arithmetic words. For a signed sum of $n$ marks use $\lceil\log_2(2+2n)\rceil$ bits plus scale. Widths add under products. This gives bounds $S\le C(1+l_W)^j$ and at most $C'(1+l_W)^{j'}$ clocked bit and site operations per frame for fixed finite exponents, even with serial sweeps and the whole slab charged at every logic tick. The exponents and coefficients are obtained by summing the finite loops and multiplying the nested loop bounds.

Fixed precision for normalised work is sufficient after exact identification and physical guard checks. Mark whole fills separately as the actual counted fuel jumps. Pay for their read gate and monitor. The cap lengths and timing limits can be read by dry contact scans. They carry no response table. The timing schedule is generated by the circuit using periodic clock pulses and the physical shutters, with the receipt strobe invariant under padding. Complementary loads prevent unused work from revealing the outcome. Private shells can be serialised as in Lemma~\ref{d:V:lem:funded}, with independent holding exposure preserved.

Use guarded integer jumps with a paid, isolated full latch and a snapshot register, no tap into a carry or separate exchange pan. One realisation under the atomic packet convention charges a local ripple on each admitted jump of a monotone fill. There are at most $\sum_{j\ge0}\lfloor W/2^j\rfloor\le2W$ flips from zero, at most twice the sweep length plus width on a partial sweep. Prepay a linear auxiliary account on each fill including settlement of the last carry, and charge its actual operations and unused export. This is separate from the clocked general processor. Keep the general processor inactive during the rapid fill.

The cost bound relies on this jump convention or on an exact mechanical snapshot of packet displacements using a balanced sum and paid binary displacement stops. Clocking the entire slab on every filling increment would add a size-dependent factor. In the snapshot realisation use a rigid equal-arm summing lever, guarded half-range, quarter-range and successive binary test displacements, restoring an overshoot at each step. The invariant is that the residual lies below the next doubled test distance. Successive subtraction therefore reads the integer in $O(l_W)$ stops, where $l_W$ is the register width. Include the repeated lever or register cells in the copied layout, the strokes and return force in the budget. The ladder can be dormant during filling. Timing and threshold accuracy here are ideal mechanical assumptions.

Choose $K$ larger than the total nonmaintenance exchange foreground debit. Choose the cap so that $W_C+2$ is a multiple of 1000 and nonrepair foreground costs stay below $.04W_C$ between fills. Test units pay their own imports and maintenance. With \eqref{d:eq:x} this is feasible since every fixed power of $\log W$ is $o(W)$. Allow $W_C$ of order a sufficiently large constant times $L^2(1+\log L)$, including mechanical work. Choose a positive logic tick less than the shortest available logic slot divided by twice its finite operation bound. During extended calibration trials, the founding support incurs its own holding, leakage, fuel and maintenance charges, independent of the test-unit hazards. Old duty continues until the declared startup deadline. Calibration can draw on supplies beyond the single local store used for the operating exposure.

\noindent\textit{Commissioning and repeated returns.}  Take aggregate preparation and startup support loss $z_A$ below $.001$. Choose the number $a$ of separately loaded commissioning frames so that $(1-.49)^a<.001$. In each frame the fresh draw matches with probability $1/2$. Given a match, the combined loss in pairing, fitting and validation can be kept below $.01$, giving success probability at least $\frac12(1-.01)>.49$ conditional on reaching that attempt without an earlier error. Keep the stable segment once committed. Reset only failed scratch. Conditional multiplication up to the first erroneous decision yields $p_A\ge1-z_A-(1-.49)^a-\eta'/4>.995$. This probability is conditional on the specified hardware and founding support. A per-region calculation must also include the probability of obtaining them.

For either relative draw, subtract losses below $.002$ for each of five groups comprising preparation, disposal, fitting and validation together, apparatus restoration and refill. Also subtract combined postcommit losses below $.005$ and combined reporting and switching losses below $.001$. There is slack up to $.02$ for auxiliary engagement. On the potential matched service races this leaves
\[
 .815(.999)-.02=.794185>.79,\qquad .95(.998)-.02=.9281>.91 .
\]
Use these losses on each start. A successful turn moves the material in $\cat$ or changes the compulsory routing in $\ex$. No outstanding current request remains. Paid fitting and validation on the new route restore rank, while a stay keeps both segments. In $\cat$ complete regrowth and readmission, clear the test site and restore the projection and fuel. In $\ex$ complete readmission before final maintenance, use the prepaid reset at closure and export the actual residual before a new load. Include the actual completion times and work receipts of Lemma~\ref{d:V:lem:funded}. The stored tables stay valid under stationarity.

Let $\mathcal E$ be the covered instrument class with these receipts and both protected records. The paths in the preceding lower estimate end in $\mathcal E$, so $K_b(x,\mathcal E)\ge l_i$ for each $x\in\mathcal E$. Starting with $\nu_A(\mathcal E)=p_A$, restriction to this class after each draw and induction give \eqref{d:eq:k}. Conditioning on the actual endpoint avoids subtracting a global error allowance from the product. Pre-sample relative draws only for this calculation. Under the fresh prior, requiring every draw to be a reversal introduces the factor $2^{-r}$. Exactly one unannounced extra switch in an initial wait of length $t_f$ before the relevant staging or loading, and none elsewhere in the frame, has probability $\alpha_s t_f e^{-\alpha_s D}$. The same matched path after this switch gives a positive probability of recovery. No such result follows for changes after an irreversible choice. This completes the proof.
\end{proof}

\subsubsection{Histories contributing to successive returns}\label{d:sec:finite}

An individual can continue in service after losing a contact that it would need for another change. To calculate successive returns we therefore keep separate probabilities for service, re-engagement and verification.
\begin{lem}[Aggregation and re-engagement]\label{loc:physics-machines-5497}\label{d:rS23}\label{d:lem:finite}
At fixed size the padded, discrete version of this construction gives finite matrices for primary service, physical re-engagement and the verified restrictions. On covered entry let $A$ denote either the verified powered return $K=(K_0+K_1)/2$ or the actual powered re-engagement below. Let $A^+$ be its part with a locally correct funded turn and restored working instrument. Then
\begin{equation}\label{d:eq:A}
 l_i\one\le A\one\le D_i\one,\qquad A^+\one\ge(l_i/2)\one,\qquad
 D_\cat=.820,\quad D_\ex=.951 .
\end{equation}
\end{lem}
\begin{proof}\label{loc:physics-machines-5504}
Retain layout, all occupancies, molecular words, loads including stored strain, damage and energy registers, covers, contact integrity, detents, true persistent modes, input at loading, guards, measured tables, data and scratch banks, and all pending phases and clocks relevant to later decisions. Integrate over continuous times inside a period. For a transient generator $T$, entry $L_0$ and arrival rates $B_0$ this gives $L_0\int_0^D e^{tT} B_0\dd t$. For ordered deadlines multiply the corresponding propagators and deterministic maps. Do not assign exponential holding times to deterministic closures. At the common strobe either quench residuals, keep finite physical occupancy with memoryless or restarted clocks, or retain actual obstructions.

Use discrete levels with no observable analogue residual. Every episode counter has a finite bound and closes only when the closure cost is paid. During the stationary phase, use the stationary table with no expiry. For unrounded traces, couple the future clocks whenever the listed state variables agree. There is one eligible context and one rank policy. Any positive weights preserve the span, all scheduled work is padded and no other decision reads those values. Thus all next data, expenditures and relevant marks agree in law by induction over instructions. The finite precision implementation preserves this, enforcing positive weight for each retained nonzero row. A controller whose actions depend on a continuously varying trace need not have this reduction.

For the realisation that attains the sharp operating bound, use a physical series latch requiring timely cleanup, seat receipt, re-engaged supply, empty test sites, a closed paid episode, actual record receipts, correct structural signatures and observed nondegenerate spans. On a claimed catalytic move require the observed opposite tip, travel end and new seating. Require actual actuator position and guard clearance in either plant. Late closure leaves the cooled pin open permanently for active use, while supported passive states still count. After an unsuccessful displacement, retain the incumbent or record an actual new seating. No rollback is free. These are additional physical restrictions of Section~\ref{d:sec:scarcity}. The primary kernel still counts any service achieved despite an obstruction.

The latch cannot know whether an inference was correct. After covered acquisition, the immutable table for both positions and the stable row remain covered. A stay keeps the seat and records. An accepted re-entry after change pairs the real new detent with the opposite real tip in $\cat$. In $\ex$ it retains the real detent. A misleading new validation may change the evidence but cannot change the measured rank, anchor vector at that detent, the stable slope, the fixed table or the next eligible context under these checks. Require the registered admission ranges at closure and the bounded scheduled work also on this branch.

The next comparison uses the actual deployed reference and a fresh draw. Thus the same paths used for the \emph{next} local lower bound remain available even after a misleading history. This does not certify the old inference. Retaining correct evidence throughout uses $K$ only. Applied to each eligible row, Theorem~\ref{d:th:paid} gives the two lower bounds. The obligatory final races give the upper bounds by \eqref{d:eq:x} and the two repair factors, allowing $.001$ for changes. A controller can never change $x_1$ at the final real load in this port family. Derivative probes are confined to copies. Any other modes accessible to damaged controllers belong to the full product and fall outside this invariant set.
\end{proof}

For a finite success matrix, uninterrupted service forever has positive probability exactly when a closed stochastic class is accessible (Proposition~\ref{d:G:prop:repeat}). Infinitely many changes also require a marked transition of positive probability in such a class (Proposition~\ref{d:prop:access}). For a specified restoration target the first-hit probability is the least nonnegative solution equal to one there, zero on loss, and $h=Ph$ elsewhere, with deadline phases appended. Iterate from the target indicator to count finite hits. In this model, the compulsory races make the probability of uninterrupted service forever zero, however large the upstream store becomes.

\subsubsection{The underlying service law and the certified part}

For a fixed assembled policy, let $P_t$ be the physical substochastic kernel on $\fserv_t$. Let $K_b$ be its restriction to a correct funded return on draw $b$ with the further local checks of Theorem~\ref{d:th:paid}, conditional on this draw. Use $K=(K_0+K_1)/2$ on the stationary ready experiment. A working geometry may have many possible initial tables. Keep its actual subprobability row $\mu_A$ after acquisition. A failed initialisation with a living incumbent has a separate row in the primary law $\mu$. Let $c_t$ be the expected debit of a whole attempted period, including failed prefixes.
The survival and expenditure identities for this conditional start are the single-layout specialisations of \eqref{d:eq:master}--\eqref{d:eq:charge} with the ordered kernels of \eqref{d:G:eq:k}.

The last estimate in \eqref{d:eq:k} uses the covered entrance $\mu_A=\nu_A$.
Use $\mu$ of mass one when starting from all living and failed alternatives with appropriate cemetery rows, or the actual entry submeasure for a joint event. Add startup costs separately. The last bound in \eqref{d:eq:k} conditions only on the indicated pre-sampled draws. Requiring all $r$ fair draws to be reversals contributes a further factor $2^{-r}$. The index $i$ denotes the system. These are first-passage formulas. Condition at successive phase boundaries of the augmented process, keeping the real endpoint for every service, and multiply the probability of reaching a step by its \emph{whole} conditional debit for the sum. When a homogeneous transient part has subgenerator $T$, initiation $L_0$ and arrival rates $B_0$, the arrival term is $L_0\int_0^D e^{tT} B_0\dd t$. For timed phases use their ordered kernels including deterministic boundary maps. Replacing a growth time by an exponential of the same mean is unjustified.
\subsubsection{Access to the separate intervention experiments}\label{d:sec:intervention}
The precursor and registry comparisons can be run on the same instruction set. Keep their priors separate from the fair repeated-draw law. The survival threat at conditional reversal probability $p$ is
\[
 1-C_R((1-p)R_5+pR_3)\quad\text{or}\quad 1-R(.95(1-p)+.05p).
\]
The two values at $p=.35$ and $.005$ differ by $.345 C_R(R_5-R_3)>.027$ or $.345(.90)R>.30$. They straddle $.185$ by substitution. An independent wire has zero population contrast. With errors below $.002$ per cell the predictive wire is identified by the registered comparisons even after permutation. For a required count $m$ and least positive cell frequency $f$, the chance of too few instances in $l$ independent frames with $lf>m$ is at most $e^{-2l(f-m/l)^2}$ by the same bounded-variable proof. Charge these additional frames. On a high threat use the paid next comparison slot by $T$ in $\ex$ instead of the routine $2T$ recheck, or the pre-demand slot in $\cat$, always giving a demand priority. At $p=.35$ the larger posterior error is at most $.65\epsilon/[.35(1-\epsilon)]$. At $p=.005$ the analogous bound is $.995\epsilon/[.005(1-\epsilon)]$. The rare unprotected comparison cell has mass at least $.005(.84)(1-\epsilon)>.004$. Use $.004$ in the ratio proof, changing the sample size, with $\epsilon\le10^{-7}$. No prediction is borrowed for the fair draw.

Compare the first committed row alone to both rows, with paid sham exposures on the first-only arm. With both rows protected, the only compatible step before any new result is zero. With only the first row the projected fraction is above $.98$. In $\cat$ use $|2p-1|\ge.30$ in the short forecast, $a_w/1000<.0041$ and $a_d/2\ge.25$. In $\ex$ the weighted sums differ only by a work contribution at most $r_X U/(W_X+2)<U/4$, so $(1-p)A_{\rm old}-pA_{\rm opp}\ge(.30-.35/4)U$ and $R'/R<.0012$. The strict bounds persist under the chosen tolerances. An uncommitted comparison has no record to release. Under the \hyperref[d:release:eligibility]{release-assay eligibility rule}, with no prior productive mark there is no eligible conflict on a quiet input. When the threat is high and both rows are protected, setup and release testing require at least one operation even if the report is missed.

This gives exactly the three zeros and one positive count of \eqref{d:vtag:63}, with no observation of the true load. Where a meter is the same powering node with reading $w/C_{\rm node}$, a rise $\Delta m$ requires net added work $C_{\rm node}\Delta m$. Disconnecting the readout from the powering node invalidates that conclusion.
The calibration for the uncommitted case, with denominator at least $.004$, uses the changed posterior odds and the earlier exchange block of length $T$ in place of $2T$. These intervention cells remain separate from the independent service calculation.

To measure the value of retaining information, take the two-cue condition of \eqref{d:vtag:18a} and assign equal probability to the two possible mappings from cues to meanings. Without a further assay or retained physical information, the fresh cue has the same distribution under both mappings. Conditional success in decoding, averaged over this interchange, is at most $1/2$. More generally, if the two retained-state laws have total variation $d$, the same density maximisation as Proposition~\ref{d:prop:info} gives $(1+d)/2$. For a measured ordering gap $g>0$ on paired differences in $[-1,1]$, $n$ paid training pairs with fixed gap have probability at most $e^{-ng^2/2}$ of nonpositive mean on the potential completed experiment.

With one retained order bit, the joint probability of acquisition and a correct decision is therefore at least $S_A-e^{-ng^2/2}$, where $S_A$ is actual acquisition and retention survival. A lost bit, formation hazard or passive cue revealing the interchange changes the comparison. The full machine can carry that bit, as can other devices. In the no-cue catalytic case the commissioning contrast in Theorem~\ref{d:th:paid} instead pays for assigning the observed tip to its repair detent. A stored predictor by itself cannot reveal the next independent load.

\noindent\textit{Isolation and interventions on the meter.} 
Deleting only transfer makes the first split in \eqref{d:eq:x} impossible to serve. With conditional probability at least $p_0$ of that split at every period, isolation gives at most $(1-p_0)^n$ by conditioning, even with perfect prediction. With the fair split the covered paid lower bound is $.91^n$ for the coupled pair. In the alternating example of Proposition~\ref{d:rV71}, the two-for-one transfer and maintenance use all three packets in each period. Without transfer each member fails in its first period without input.

For the shared-node intervention of the protected program charge refresh and writes at the real work node, disallow a second readout or post-lottery retry, and restrict corruption to the displayed report given its paid history, a shunt or a disconnection. The actual authorisation gate remains on the node. If the true funded choice $b_h$ strictly maximises conditional horizon service $v_h$ among different executable decisions at each reached history, randomising the report loses at least
$\E\sum_b K(b\mid h)(v_h(b_h)-v_h(b))$,
where $K$ is the induced choice law. Condition at each choice, including the actual fallback or a zero outcome if an operation is disabled.

A shunt can only disable a choice or cause loss under the prescribed binary drive. The lower bound is positive when a strictly worse choice is executed with positive probability. These hypotheses hold for the certified allocation and terminal choices above, where the seal prevents another observation and surplus work cannot improve the funded actuation. With one packet left and no refill, a shunt disables repair. If the system starts one step below failure, the event in which a repair precedes the only damaging hit in the interval has positive probability. With the packet removed, that hit is fatal. Coupling the damage clocks shows that the other paths cannot improve. Changing wiring, delivering new information, or modulating the pulse invalidates the comparison.
For the finite horizon, chosen before tightening the operating tolerances, Proposition~\ref{d:V:prop:readout} verifies the comparison using \eqref{phys:tube} with all surviving obstructions retained. The argument does not assert uniform strict optimality at unbounded horizons with fixed error rates.

\par\Needspace{15\baselineskip}
\noindent\textit{Identity and the external interpretation.} 
At the specified boundary, birth in the model occurs when the individual first maintains the support needed for its own operation. An individual may lose the capacity for another revision while it continues to function. To distinguish suspension from death, remove external replacements and ask whether an internal route to resumed operation remains available at any admissible time. Death requires both cessation and loss of that route. Missing a service deadline alone does not establish death.

The cases in Section~\ref{d:V:sec:intervention} illustrate how the boundary and permitted supplies affect this test. A sterile cell can continue operating, a protocell can restore its own boundary and a viable spore can retain a route to reactivation. An isolated virion fails the restoration test if it requires host machinery outside the boundary. A bare reaction network or a flow-fed flame may lack the required boundary, while an artificial system can meet the conditions. Whether the tests identify all and only living systems remains open.

The examples also distinguish protected information from individual identity. During a successful change of route the protected span loses a dimension, then regains it in the same individual. Conversely, two separate lineages can carry identical records.

\addtocontents{toc}{\protect\contentscontinuation}
\bookpart{occupation}{Entry, survival and occupation}
  {The system that survives longest after commissioning need not be the one most often found in service.}
  {The occupation calculation includes the cost of reaching the operating state and the time spent inactive. Sections~\ref{d:block:14}--\ref{d:block:16} trace the reserves through repeated uses. Sections~\ref{d:block:17}--\ref{d:block:19} compare entry, long histories and occupation. Section~\ref{d:block:20} asks when an intervention can distinguish competing mechanisms.}

\section{Accessibility and finite resource cycles}\label{d:block:14}
A successful trial can establish that a transition is possible. Sustained service requires a sequence of edges whose payments can all be made in order. We distinguish access from a given initial state, access with a sufficiently large but finite initial stock and the asymptotic rate at a specified capacity. The distinction is important when some changes are irreversible.

\subsection{Onset, retention and accessibility}
\subsubsection{Actual renewal and collapse}\label{d:sec:actual}
For a fixed realised apparatus with a finite stock grid, form the graph of positively weighted transitions on the true physical states. Compute the unconditioned subkernel $K_B$ by the local operation tree, including fallback. A system may remain in service after losing the capacity for revision. Determine the accessible support of present maintenance and the accessible support of marked renewed changes separately. If an observation-restricted design is being synthesised, these tests apply to each installed admissible design. A path that requires different decisions at indistinguishable states is inadmissible.

\begin{prop}[Onset, reachability and indefinite time]\label{loc:core-access-8}\label{d:rS11}\label{d:prop:access}
For a given initial law the following tests apply.
\begin{enumerate}
\item[\textup{(i)}] Under the operational definition, a self-maintaining organisation must establish its support and restore the relevant enabling condition internally after depletion. Test the latter by tracing material or work from the continuing unit and interrupting the route under the matched input. The first occurrence of this marked transition has the first-passage law below. Mere external replacement is a different mark.
\item[\textup{(ii)}] Arbitrarily many services are accessible precisely when a directed cycle is reachable. Arbitrarily many renewed changes are accessible precisely when a reachable circuit contains a genuine renewal mark. When a cycle is reachable, the largest frequency threshold that can be met along arbitrarily long paths, up to a vanishing tolerance, is the maximum reachable cycle mean of the mark.
\item[\textup{(iii)}] Uninterrupted service forever has positive probability if and only if a closed stochastic class within service is accessible. Infinitely many marked changes on such histories have positive probability exactly when a reachable class of this kind contains a marked edge. The laws allow eventual actual death, permanent loss of revision, reversible inactivity, and mere missed deadlines to be distinguished.
\end{enumerate}
\end{prop}
\begin{proof}\label{loc:core-access-16}
Start from the unresolved entry row $\nu$, retaining the physical phases and marks for the test. Split transitions from unresolved states into continued waiting $U$, first restoration $V$ and failure before restoration $D$. Include loss explicitly, so $U\one+V\one+D\one=\one$. First restoration at $k\ge1$ has mass $\nu U^{k-1}V\one$. At the deadline $r$, the respective probabilities of restoration, failure before restoration and continued waiting are
\[
 \sum_{k=1}^r\nu U^{k-1}V\one,\qquad
 \sum_{k=1}^r\nu U^{k-1}D\one,\qquad \nu U^r\one .
\]
Their sum telescopes to $\nu\one$. Account separately for mass already resolved at entry, including failed formation when averaging over the initial law. An event that only claims a counterfactual change of function needs the deletion comparison in Section~\ref{d:sec:observ} in addition to the product. A physical role existing at time zero can be tested by a time-zero intervention.

A finite path of positive-weight edges has positive mass. Remove successive closed subwalks to leave a simple path of bounded length. This proves the cycle upper bound and necessity. Entering and repeating a maximising circuit proves attainability in the stated sense. In the finite chain with a cemetery state, every transient state has a path of bounded length and positive probability to a closed class. Taking the smallest such probability and iterating proves eventual entry almost surely. Within a finite irreducible stochastic class every positive edge is visited infinitely often by the same block argument. On an arbitrary state space the probability of uninterrupted service forever is still $\lim_n\Pr(F_n)$ by continuity from above. Graph recurrence alone does not give the finite-class test there.
\end{proof}

\noindent\textit{Availability and use of an option.} 
Fix an endpoint and consider a fresh paid challenge. One can require both a positive chance of actual change with service and a service probability at least $\alpha$ in this same trial. Test both inequalities on the same funded program, using the specified information law or requiring one program to work throughout an uncertainty set. A blind policy cannot suffice when $\alpha$ exceeds the blind ceiling. Let $A_0$ be the set of endpoints that pass both tests. Under the actual intervening policy, the probability of regaining this ability is the least nonnegative solution of $r=1$ on $A_0$, zero on prohibited states and $r=Pr$ elsewhere, by iteration from $\one_{A_0}$ over the intervening kernel $P$. Include countdown and observation history when needed.

In a finite, fully observed state space, iterate $S_{j+1}=\{i\in S_j:\exists a,\ K^a(i,S_j)=1\}$ from the allowed region. An implementable selector on the stabilised set guarantees perpetual service. Conversely, induction shows that a policy guaranteeing service cannot leave any of these sets on a branch of positive probability. With partial observation use the program product. For a compulsory miss hazard bounded below by $\epsilon>0$ per surviving history, service has probability at most $(1-\epsilon)^n$ even with a restoration path at each return.

Let $J_e$ be the bounded nonnegative mark of a reference word $e$. Under the normalised law \eqref{d:eq:shadow}, the stationary mean is $\mu_J=\sum\pi_i q_e J_e$, with $\pi_i$ the stationary probability of the origin of $e$. With $\mu_J>0$, any lower frequency $r<\mu_J$ gives the following deviation bound for some $C,c>0$
\begin{equation}\label{d:eq:marknew}
 \Pr(F_n,\,{\textstyle\sum} J_e\le rn)\ \le C R^n e^{-c n}
\end{equation}
in the hard experiment. Indeed, weight each word by $e^{-t(J_e-r)}$, use \eqref{d:eq:shadow}, and differentiate its log root at zero. The derivative $r-\mu_J$ is strictly negative. For example, if the service mass has lower geometric rate greater than $R e^{-c}$, division by that mass gives exponential decay of the conditional lower tail. Both passing regimes have this property for all sufficiently large fixed $B$. The same argument applies to mixtures with the corresponding service lower bound and a uniform upper estimate in \eqref{d:eq:marknew}. For soft alternatives the same conclusion holds if the normalised priced rows admit a common vector bound with a factor strictly below one. This follows for the reference and a finite menu of strict substitutions by continuity of the priced right vector at zero and the fixed gap, using the branch argument of Theorem~\ref{d:th:deviate}. If a mark requires an additional reserve at the end of a word, the lower-bound proof can set aside a fixed amount of stock, at cost $B\mapsto B-O(1)$ on inherited ports. On a replaceable port repeat the prefix test of Section~\ref{sec:data}. One cannot infer renewal from positive service alone when $\mu_J=0$.

\noindent\textit{Exact feasibility tests at fixed resources.} 
If a marker changes the condition being optimised, split the state by its monitor and use the exact finite reachable matrix. To require a mark at least once every $d$ demands, track its age and terminate the path at the specified bound. To require an indefinite future capability without insisting on immediate use, compute the reverse-reachable set of the marked circuits and keep it separate from a positive-stock endpoint. Under monotone transport, the smallest integer capacity with a given support property is the first integer that passes its test. For a fixed proposed return word, we can decide whether any finite capacity permits indefinite repetition.

Split its induced partial permutation into chains ending in destruction and surviving cycles. Check all guard prefixes from each new load through the chains, including concatenation across copies. A surviving cycle must have total use nonpositive over its rotation period. These conditions are necessary and sufficient for indefinite repetition of the word from some finite, initially full store in its starting mode. Follow each chain from its birth, and on a cycle bound the use in any interval by the maximum over two full rotations, since full rotations add no positive use. A finite prefix leading to that mode must deliver the required starting stocks or itself pass the same test. Conversely, a funded circuit in any finite-state installation supplies such a word. We give more readily computed tests for important cases in Section~\ref{d:sec:balanceold}.

\subsection{Transport and accounting for reserve stock}
\label{d:sec:transport}

We start from H1--H3 of Section~\ref{sec:transport}. A successful word still specifies its ordered transfers, the partial one-to-one routing of inherited stock and the paid loads at new ports. Excess receipts spill immediately, so replacing a sequence of payments by its net balance can change feasibility. Access must be paid for even when its probability has no effect on a long-time exponent.

We consider two variations. First, we test access when the initial supply may be too small to reach the fully stocked state of H3. Second, we vary the rule in H4 that each required trial must be funded when due and that a shortage ends service. In the comparison of Section~\ref{d:sec:choice}, an individual may instead bypass an update and continue to function. We account for the cost and service probability of the bypass separately. Its value need not match that of the prescribed trial.
\subsection{Exact tests when the ideal rate is lost}\label{d:sec:balanceold}\label{d:sec:flow}
\subsubsection{Accessible reserves, partial losses and arbitrary fixed charges}
A positive mean supply cannot pay for an initial withdrawal that exceeds all accessible stock. To handle such starts, we look for a funded sequence that returns to the same mode with at least as much stock as it had at entry. Use lattice amounts in common units per store, fixed resolved plans, and H2 with the same probabilities on every funded word. A capped installation is obtained by clipping these lists. Initial stock is fixed, or is drawn from the actual support of finite paid preparations that remain possible at all larger caps with at least the same initial stock. The probability of entry may be arbitrarily small as long as it is positive.

\begin{thm}[Funded return blocks]\label{loc:core-access-48}\label{d:rS17}\label{d:th:cover}
For finite tests only, allow the store to operate without an upper capacity limit. Say $(i,x)$ is \emph{covered} if a paid finite prefix can reach mode $i$ with stock at least $x$. From \emph{exactly} $x$, let $U_n(i,x)$ be the summed reference mass of feasible length-$n$ words ending at the same mode with stock at least $x$. Then
\begin{equation}\label{d:eq:cover}
 \sup_{B<\infty}\Lambda_B
    =\sup_{(i,x)\ {\rm covered},\,n\ge1} U_n(i,x)^{1/n}.
\end{equation}
One may price each word by any fixed positive factor for measured use, expenditure or renewal marks independent of the clipped amounts, in both expressions. Fix a finite set of starting states with finite stocks. If varying the installation size permits arbitrarily long service, a single finite installation permits service of every finite length. A reachable self-covering block containing the required mark is necessary and sufficient for some finite installation to allow arbitrarily many such marks, when marks have the same invariance. A bounded monitor requiring a correct change within each given interval can always be included in the mode.
\end{thm}
\begin{proof}\label{loc:core-access-56}
Choose one finite ceiling large enough for the prefix and \emph{all} the finitely many counted paths of length $n$ from $x$. The stock at entry need only dominate their starting stock. Clipping is monotone, so each block ends with stock at least $x$ even after repeated uses. Multiplying gives the lower rate, without revealing any stochastic choice or the physical mode to the controller. Conversely, take a diagonal return in the mode-stock product at a reachable state of a fixed installation. Its entry prefix with no upper wall covers that state. Removing the upper wall starting at the \emph{capped} stock can only increase every return stock. Distinct event histories remain distinct in the sum. By repeating the return, we see that the diagonal entry raised to the reciprocal of the path length cannot exceed the largest accessible root. The supremum over diagonal entries and lengths reaches that root in the limit by the cyclic Perron theorem on a maximising block. This proves \eqref{d:eq:cover}, including the zero case and the priced version. No equality of the lifted initial stock with a stock actually reached without clipping is needed.

For the length assertion, build the tree of feasible words with no upper bound from the fixed starts. Finite branching and unbounded depth give an infinite branch by repeatedly choosing a child with unbounded descendants. Select an infinite subsequence in the same mode. Each integer coordinate admits an infinite nondecreasing subsequence (a repeated value or an increasing subsequence). Successive extraction over finitely many coordinates gives two ordered stocks. Their intervening word is a covered return. Equivalently, explore to dead ends or the first comparable pair in the same mode on a branch. If there is no such pair, the tree is finite by the argument just given. For a required mark use a marked circuit in a finite capped graph and lift it, or repeat a covered marked block. The ability to delay a mark arbitrarily long does not imply the ability to repeat it.
\end{proof}

This argument uses only order preservation, finite branching, stable finite prefixes and a discrete coordinate order for the extraction. It extends to stock mergers satisfying those conditions even though the sharper ancestry formula may fail for them. If a smaller stock enables a different successful branch that cannot be replayed, the exact finite products apply instead. A sequence of different initial fills increasing without bound can supply $n$ withdrawals with no renewal for every chosen $n$. That example explains the fixed-start qualification.

\noindent\textit{An alternative proof of the no-loss criterion.} 
For rational packets, after passing the prefix test of Section~\ref{sec:data}, ignore the replaceable coordinates above their finite thresholds, start inherited labels full and keep their finite permutation in the mode. In this enlarged state space the inherited stocks form an ordinary additive system. Its unpriced supremum over finite capacities equals $R$ exactly when the stationary edge frequencies of \eqref{d:eq:shadow} have all mean uses nonpositive, by the flow argument just below. The labelled paths project one-to-one from a fixed labelling and no hidden selector is needed. The reset obstruction separately costs a fixed block factor by the ancestry lemma in Section~\ref{sec:data}. This verifies both directions of the zero-loss conclusion independently of the diffusion and exponential estimates.

\subsubsection{Which balances can finite stores realise?}
For fixed finite capacity use \eqref{d:eq:master} with the stock in the state. Now vary additional upstream capital, holding the local learner and all of its guards fixed. Let a successful word $e:i\to j$ include the whole attempted plan $a$, actual marks, its probability $p_e>0$ and integer net upstream input $g_e\in\mathbb Z^s$ before spillage. Row sums at most one allow losses. All transfers per store within a period have total absolute value at most $K_s$. From ample stock the word law is fixed, subject only to upper clipping. Stocks finish at $b'\le b+g_e$. Low stock may suppress words. It cannot grant an unlisted successful transition. Where an empty bin enables a beneficial bypass, include the corresponding choice in the menu or use the exact finite product. The price and time of local access are bounded uniformly in the chosen passive bin size. Initial fills, storage hardware and any selector memory are explicitly paid for each size.

Allow either a fixed physical policy on augmented modes, including hidden ones, or a finite menu of whole paid causal plans on publicly sufficient modes with a paid finite periodic selector. Include any observation inside its proper plan. The fixed policy has one row per mode and needs no selector. An observer cannot choose by the value of a hidden variable. In the second case permit passive storage of a finite cyclic list of public maps, with bounded local read and advance cost included in the rows. For each fixed length, random contact choices can form the list at a positive initial cost. If the physical law excludes such a selector, the converse for a menu of plans need not hold.

One physical selector is a ring of finite instruction blocks, one addressed by the current head. One tick transfers activation to an adjacent block. There are finitely many modes, so the lookup, detection, advance and padding costs have a common bound independent of ring length. Each block costs material and writing work up front. The unaddressed blocks and occupied stores hold passively under the idealised law. Charge the same step to a constant selector. This assumption permits a scaling statement with increasing capital. It does not cover increasing leakage whose cost is omitted. Section~\ref{d:G:sec:one} will not need the ring.

\noindent\textit{Scope of the optimisation.} 
For each fixed finite cap vector $M$, lawful initial fill $b$, and funded selector $\pi$, take the geometric factor $\limsup_{r\to\infty}\Pp_{i_0,b}^\pi(F_r)^{1/r}$. Denote the supremum of these numbers by $\Lambda$. We allow every finite initial fill paid from the declared startup resources of that size. Equivalently allow any prescribed finite buffer to be reached with positive probability and finite cost before the run. The order of operations is important. Taking $M$ proportional to the future run length \emph{inside} the limit can erase the need for renewal. The upper bound permits separate optimisation of the policy for each horizon at a fixed cap.

The lower bound uses one fixed finite policy for each approximation.
Write $K=K_s$ for the bound on within-period absolute transfer. Here $g_e$ measures additions to stock, so its sign is opposite to that of net use in Section~\ref{sec:transport}. Write $H_p=H$ for the flow objective. For measured modes the initial mode is $i_0$ and the plans form the public menu $A_i$. In the fixed hidden process each row has a single installed plan.
Keep modes accessible with some paid finite fill. Within each strongly connected component omit crossing edges. Interpret $x_e$ as the long-run share of word $e$. The total flow must balance at each mode and the net input to every store must be nonnegative. These requirements give the set
\begin{equation}\label{d:eq:poly}
 \mathcal X=\left\{x\ge0:\ \sum_e x_e=1,\quad
 \sum_{e:o(e)=i}x_e=\sum_{e:t(e)=i}x_e,\quad \sum_e x_e g_e\ge0\right\}.
\end{equation}
Here $o,t$ are origin and target. Remove edges absent from every such flow, split the resulting components and repeat until the components and edges no longer change. Access paths remain the original ones. Let $\mathcal B$ be the surviving components, $x_{ia}=\sum_{e:i,a}x_e$, and
\[
 H(x)=\sum_{x_e>0}x_e\log(p_e x_{ia}/x_e).
\]

With the zero convention, $H$ is continuous, concave by log-sum and nonpositive because each physical row is substochastic. Selecting a command contributes no additional entropy term. Each retained edge is certified by a linear feasibility test. Averaging the feasible flows that certify those edges gives a single flow positive on every remaining edge in the component.
\begin{thm}[Finite capital, arbitrary correlated additive words]\label{loc:core-access-91}\label{d:rS18}\label{d:th:balance}
For either decision structure, the supremum of the uninterrupted success factor $\limsup_r\Pr(F_r)^{1/r}$ over allowed fixed finite installations is
\begin{align}
 \Lambda&=\max_{E\in\mathcal B}\exp\left\{\max_{x\in\mathcal X_E} H(x)\right\},\label{d:eq:flow}\\
 \exp\max_{\mathcal X_E}H&=
 \inf_{\theta\ge0,h>0}\max_{i,a}\sum_{e\in E:i,a}p_e e^{\theta\cdot g_e}h_{t(e)}/h_i .\label{d:eq:dual}
\end{align}
Use zero for an empty outer maximum. It occurs precisely when each finite installation has a finite bound on successive successes. Otherwise, some installation supports every finite length. If $\Lambda<1$, the probability of uninterrupted success decays exponentially for every fixed installation. The same results apply to the independently marked return restrictions.
\end{thm}
In particular, restricting the menu to avoid a physical route or counting only marked transfers uses the same formula with the other words killed. There is no renormalisation. In the public case the upper bound even permits different policy choices at different horizons for a fixed cap.
\begin{proof}\label{loc:core-access-101}
The proof first bounds the rate at fixed capacity, then projects a recurrent class onto the mode graph, constructs finite stores approaching the bound and derives the price formula.

\emph{1. A fixed finite store.}
On pairs of mode and stock, include all admissible plan rows with depletion killed and overflow clipped. For an upper bound one can use the full row menu with all successful outcomes that the stock permits. In a relaxation based on domination, each such outcome must advance to a finite stock $b'\le b+g_e$ and have mass at most $p_e$. Split an outcome if necessary, with total mass at most $p_e$ for that word. Allow all permitted discard choices in this finite relaxation. A word can give its mass to any single allowed next stock or be killed.

A split or a reduction of mass is a mixture of these finitely many pure options, so only finitely many rows are needed for maximising a nonnegative continuation. The argument also applies if we retain only physically possible rows. Let $T f$ be the rowwise maximum of these finite nonnegative matrices applied to $f$, including a zero row for a dead end. Then $T^r\one$ bounds all $r$-period success probabilities.

The growth rate of this envelope is bounded above by the largest spectral radius among deterministic stationary row selections. Add $\epsilon>0$ to every entry of every row. After normalisation to unit sum, the perturbed map sends the unit simplex continuously into its interior. A fixed point gives $T_\epsilon v=\rho_\epsilon v$, $v>0$. Choose a maximising row in each state. The resulting positive matrix has Perron root $\rho_\epsilon$. Since $\one\le c v$ for finite $c$, monotonicity and homogeneity give $T^r\one\le c\rho_\epsilon^r v$. Let $\epsilon\downarrow0$, using continuity of eigenvalues and the finite list of selectors. This proves the upper bound for all reachable rows. Restrict the base modes to those accessible from $i_0$.
For a fixed hidden controller the only relaxation here concerns permitted stock destinations. Its physical row at a mode remains fixed. A mode reached through relaxed allocations is accessible with the same finite mode path and ample paid initial fill. No observer uses the hidden mode to choose a plan.

\emph{2. Projection of a recurrent class.}
Take an irreducible diagonal block of a selected finite matrix with positive spectral radius $\rho$. Write its states as $s=(i,b)$ and its positive right Perron vector as $v$. Let $p_{s e t}$ denote the mass assigned inside this block to word $e$ and next state $t$. The probabilities
\[
 q_{s e t}=p_{s e t}\frac{v_t}{\rho v_s}
\]
sum to one at each $s$. Take the stationary law $\alpha$ of the resulting finite irreducible chain. The flow $\alpha_s q_{s e t}$ projects to $x_e$ by summing over $s,t$. It is balanced. Stationarity of stock and $b'-b\le g_e$ give nonnegative mean net input before spillage. Its positive support is strongly connected on the visited modes, since any path in the block projects to a path. Thus each iteration of the algorithm leaves this support inside one component, with the same witness $x$. Moreover
\begin{align*}
 \log\rho
 &=\sum_{s,e,t}\alpha_s q_{s e t}\log\frac{p_{s e t}}{q_{s e t}}\\
 &\le \sum_{e:x_e>0}x_e\log\frac{x_{o(e),a(e)} p_e}{x_e}=H_p(x).
\end{align*}
The equality follows because the stationary mean of the log-vector difference vanishes. To obtain the inequality, group by word, apply the log-sum inequality and use $\sum_t p_{s e t}\le p_e$ at every state choosing the corresponding plan. This proves the upper bound even at zero material slack. If no component survives, none of the finite relaxed supports contains a recurrent positive cycle.

\emph{3. Approximation of the supremum by finite bins.}
Fix a retained $E$ and a maximising flow. Mix in an arbitrarily small amount of the full-support feasible flow. Approximate the result by a rational feasible flow $x$ positive on all of $E$. This is possible because \eqref{d:eq:poly} defines a rational compact polytope, the convex hull of its rational vertices. The approximation preserves any resource balances that must be exactly zero. By continuity the value loss tends to zero.

At a large multiple $n$ of the common denominator take counts $n_e=nx_e$, with $n_i=\sum_{o(e)=i}n_e$ and $x_i=n_i/n$. The last-departure construction in the proof of Theorem~\ref{paths} applies because the retained support is strongly connected and the counts balance. From any chosen $i_*$ there are at least
\[
 \left(\prod_{i\ne i_*} n_i^{-1}\right)
 \frac{\prod_i n_i!}{\prod_e n_e!}
\]
distinct closed words. Their log count is at least $-n\sum_e x_e\log(x_e/x_{o(e)})-O_E(\log(n+1))$. The plan frequencies must be realised without giving the controller advance knowledge of outcomes.

With a single plan, every plan probability below is one. The list is constant and simply replays the fixed physical device without observing a hidden root.
To prove that a suitable list exists, draw a table at each of the $n$ times, independently choosing a plan at every mode with probabilities $x_{ia}/x_i$. The average probability of a particular such word is
$\prod_e(p_e x_{o(e),a(e)}/x_{o(e)})^{n_e}$.
These are disjoint marked paths. Summation cancels the mode factors and gives probability at least
\begin{equation}
 \exp\{n H_p(x)-O_E(\log(n+1))\}.                                    \label{d:G:eq:type}
\end{equation}
At least one deterministic list of $n$ tables attains this lower bound. Install that list once and cycle it. The controller observes no empirical frequencies, random table draws or future outcomes.

Start each bin with at least $Kn$ and use a cap of at least $2Kn$. Any such block of $n$ periods is funded, since even the total withdrawals in a coordinate are at most $Kn$. On a tour counted in \eqref{d:G:eq:type}, each coordinate that never clips ends at or above its starting value by \eqref{d:eq:poly}. Otherwise its last overflow leaves at least $2Kn$ before at most $Kn$ further withdrawals. Thus each counted tour ends with at least $Kn$ in every coordinate and at $i_*$. The cyclic list has returned to its first instruction. Repeat, retaining at least the product of the block lower bounds.

A finite successful prefix reaching $i_*$ can be included with additional paid initial stock and capacity to cover its worst withdrawals. Choose $i_*$ at first entry into the modes of the chosen component $E$. A simple access path before that entry uses only modes outside the set, so its actions fit unused rows of the cyclic tables. Rotate the initial phase so the first block table is reached on entry. With a single plan no row choice is needed. The fixed positive prefix probability has geometric factor one. The construction neither exchanges regions nor selects a word after a failure. For the lower bound, take the long-run limit along block multiples first, then let $n$ grow and finally refine the flow approximation. If a retained component exists, the construction already gives a finite policy with a positive factor. Conversely, in any finite graph arbitrarily long positive paths imply a cycle. Repeating a feasible cycle of the finite augmented states under that policy gives a positive geometric factor, or the upper projection supplies a supporting component.

\emph{4. Prices.}
First drop the balance and material constraints from \eqref{d:eq:poly} and maximise over the edge simplex. Add to $H_p(x)$ the expression
\[
 \theta\cdot\sum_e x_e g_e+\sum_e x_e(y_{t(e)}-y_{o(e)}).
\]
For fixed $\theta\ge0,y$ the maximum is the log of the largest row in \eqref{d:eq:dual} with $h_i=e^{y_i}$. Indeed, conditional on a given row the maximising word distribution is proportional to $p_e e^{\theta\cdot g_e+y_{t(e)}-y_i}$ by nonnegativity of relative entropy. All mass may be placed on a maximising row. Empty rows contribute zero before taking logarithms.

Restrict $0\le\theta_k\le R$ and $|y_i|\le R$. The finite-dimensional compact convex minimax theorem applies to a continuous function concave in the simplex and affine in the prices. Interchanging the maximum and minimum subtracts $R$ times the sum of absolute mode imbalance and negative parts of material balances from $H_p$. Maximisers have convergent subsequences as $R$ increases. The constraint violation must tend to zero since a feasible point gives a finite lower bound and $H_p\le0$. Continuity gives the feasible maximum in the limit. Exponentiating proves \eqref{d:eq:dual} without an interior-balance assumption.
\end{proof}

\noindent\textit{Capital needed for the converse.}  At the beginning of each tour the stores must hold the specified reserves. These must be purchased or accumulated through a finite funded prefix. Replay must preserve the interior law with the same bounded access cost. Without this premise the accessible-block test \eqref{d:eq:cover}, or the actual finite product, applies. A successful circuit in an inaccessible full state gives no lower bound for a specified initial state with little stock.

\noindent\textit{An independent bound by conditioning.} 
For a fixed installation, split the path according to the recurrent stock components it visits in succession. On a segment condition the joint command and word law on success and confinement to that component. Comparing the conditional path law with the original law including death gives the negative log event probability as relative entropy. The chain rule first conditions on stock and history. Dropping nonnegative command divergences and pooling identical mode-action rows by log-sum bounds the segment log probability above by $nH(x)$ for its expected normalised edge counts. The mode imbalance is $O(1/n)$ and the net input per step is at least $-B/n$ in each coordinate for cap bound $B$. Each edge of a recurrent stock component lies on a cycle projecting to a feasible flow. That connected support survives the recursive pruning. At a fixed installation the number of intercomponent edges is bounded, and the number of ways to divide the duration grows at most polynomially. Compactness gives the same upper bound without adding any observation of hidden modes.
\subsubsection{What the balance test adds}

\noindent\textit{Failure of balance across disconnected components.} 
Take three stores. In mode A a successful loop has $g=(-1,1,0)$ and in B it has $g=(1,-1,0)$. A successful crossing in either direction consumes $(0,0,1)$, with no producer for that last stock. Every action can be deterministic. Both modes are initially accessible with enough finite capital. An equal mixture of the loops in the two modes has $H_p=0$ and zero drift. An unpruned price formula predicts factor one. The balance constraints exclude the crossings. Once the graph splits, the constraints also exclude both loops. Every finite endowment runs out after finitely many operations. Giving each stroke a common independent survival $c\in(0,1)$ changes the erroneous factor to $c$ while the true factor remains zero. If crossings instead cost a replenishable commodity supplied by a successful loop, feasibility must be recalculated. This is a material obstruction even on a connected underlying graph.
The same obstruction persists when the two modes execute a complete acquisition and metaplasticity routine. The missing coordinate pays for switching between their feeds.

\noindent\textit{Critical production.}  In an original accessible irreducible block of a fixed policy let $P_{ij}=\sum_{e:i\to j}p_e$ have root $r>0$ with left and right vectors $v,w>0$, $v\tr w=1$. The unconstrained factor of that block is retained if and only if
\begin{equation}\label{d:eq:tilt}
 \sum_e \frac{v_{o(e)}p_e w_{t(e)}}r\,g_e\ge0 .
\end{equation}
Indeed $Q_e=p_e w_{t(e)}/(r w_{o(e)})$ has stationary masses $v_i w_i$. For balanced $x$, cancellation gives $H=\log r-\sum_i x_i D(x_{\cdot\mid i}\Vert Q_{\cdot\mid i})$. Equality needs that exact row law on every visited mode, hence its unique full-support stationary flow. If feasible, this flow survives pruning. Otherwise, compactness implies a strict loss even when subcomponents are allowed. When the original graph has several blocks, at least one accessible maximal block must qualify. For menus intersect the set of unmetered maximising flows with the feasible flows on a \emph{single surviving component}. A convex combination across sites is inadmissible.

For example, let each actual test group withdraw $C_e$ and let $A_e$ count the contact sites enabled by the subsequent supported stroke. With independent capture probability $q$ per enabled site and no other effect on the unmetered law, \eqref{d:eq:tilt} becomes $q\sum_e v_i p_e w_j A_e\ge\sum_e v_i p_e w_j C_e$. This follows by splitting every word by the actual capture marks. If the coefficient of $q$ vanishes while the debit is positive, no supply probability suffices. With correlated outputs use the joint marked increments directly.

A capture clock of rate $a_e$ during enabled exposure $t_e$ gives $1-e^{-a_e t_e}$ conditional on that exposure. Charge compression to the actual stroke. A helpful response to shortage requires its own feasible menu entry or an explicit fixed-cap product.

\noindent\textit{A finite-run bound from prices.} 
Use the one-period weights of \eqref{d:G:eq:pay}. Let $b$ be the initial stock vector, $Q_t$ the count in period $t$ and $k$ a bound on the total count over $r$ periods. Here $B$ bounds the weighted expectation per period divided by the positive starting weight $h_i$. If this bound holds before pruning for every possible start and history, then
\begin{equation}
 \Pp_{i,b}(F_r,\ \textstyle\sum Q_t\le k)
 \le e^{\theta\cdot b}\frac{h_i}{\min_j h_j}\ z^{-k} B^r .             \label{d:G:eq:finite}
\end{equation}
Indeed, on a funded path $\sum g_t\ge-b$ by \eqref{d:G:eq:book}. Conditional multiplication telescopes the $h$ ratios and proves the inequality because $z^{\sum Q_t}\ge z^k$ on the counted event for $0<z\le1$. For $z>1$ the same argument bounds the upper tail $\sum Q_t\ge k$ under the corresponding weight bound. It cannot bound the lower tail with this factor. A certain loop with zero use and zero stock change has $B=h_i=1$ at $\theta=0$ and would give $1\le z^{-1}$ for $k=1$. A current probe can have a negative material increment and its producer a compensating positive increment in the \emph{same} word. With no producer, $g=-Q$ for a stock drawn only by probes. Equation~\eqref{d:G:eq:finite} then recovers a limit on the number of paid discriminations. Pruning must not be used to erase transient opportunities in this finite-run inequality.

\noindent\textit{Operational necessity at the renewal scale.} 
Compare the full successful graph with the graph of plans avoiding $J$, including all other paid experiments. Equation~\eqref{d:eq:flow} gives $\Lambda$ and $\Lambda_{\off}$. For any target strictly between them, some finite device exceeds the target and no finite device avoiding the operation can reach it. The comparison holds at that device's own endowment, since the supremum for policies avoiding the operation allows every finite endowment. One can strengthen this to an actual count of uses. Give each edge weight $p_e z^{Q_e}$, $0<z<1$. The proof of the upper bound in Theorem~\ref{d:th:balance} is unchanged for these substochastic weights. Thus for any fixed finite setup,
\begin{equation}
 \begin{aligned}
 \limsup_{r\to\infty}\Pp(F_r,\ \textstyle\sum Q_t\le \kappa r)^{1/r}
 &\le \inf_{0<z\le1} z^{-\kappa}\max_{E\in\mathcal B} e^{L_E(z)},\\
 L_E(z)&=\max_{x\ {\rm in}\ \eqref{d:eq:poly}\ {\rm on}\ E}
       \big\{H_p(x)+\log z\textstyle\sum_{e\in E} x_e Q_e\big\}.
 \end{aligned}              \label{d:G:eq:ratecount}
\end{equation}
This holds even when tests are chosen after favourable or unfavourable evidence. If the right side is below an attained lower geometric rate, paths with so few contacts are exponentially rare among the uninterrupted successes. The zero-count limit of this bound need not equal the value of a forbidden-action menu. Occasional use can connect components even at zero limiting frequency.

\begin{cor}[When repeated physical use is forced]\label{loc:core-access-198}\label{d:rG7}\label{d:G:cor:rare}
Let $Q_e$ count uses of a specified physical operation on a successful word, with $0\le Q_e\le Q_{\max}<\infty$. Write $N_r=\sum_{t=1}^r Q_t$. Assume the hypotheses of Theorem~\ref{d:th:balance}. In each component retained by the \emph{original} algorithm impose the additional constraint $\sum x_e Q_e=0$ on \eqref{d:eq:poly}. Let $\Lambda_0$ be the maximum in \eqref{d:eq:flow} with this extra constraint, ignoring empty sets and using zero if all are empty. Then
\begin{equation}
 \lim_{\epsilon\downarrow0}\sup_{M,b,\pi}
 \limsup_{r\to\infty}\Pp_{i_0,b}^{\pi}(F_r,N_r\le\epsilon r)^{1/r}
 =\Lambda_0 .                                                        \label{d:G:eq:rare}
\end{equation}
Consequently a positive threshold on the frequency of use is forced at every attained lower geometric rate above $\Lambda_0$. More precisely, for each $s>\Lambda_0$ there is an $\epsilon>0$ such that under every fixed finite policy with $\liminf_r\Pp(F_r)^{1/r}\ge s$, the conditional probability of $N_r\le\epsilon r$ given $F_r$ decays exponentially. If each use destroys a part, a bounded initial supply and no imports of that part force at least $N_r-M_{\rm part}$ internal replacements along each such path.
\end{cor}
\begin{proof}\label{loc:core-access-207}
For fixed $0<z\le1$ use \eqref{d:G:eq:ratecount}, take the outer limit as $\epsilon\downarrow0$, then let $z\downarrow0$. On a compact feasible component, maximising $H_p(x)+\log z\sum x_eQ_e$ drives the mean count to zero if this is feasible, and the maximum tends to minus infinity otherwise. This follows by subsequence compactness and boundedness of $H_p$. There are finitely many components. For the reverse inequality, approximate a maximising zero-use flow by rational feasible flows of full support as in the block construction, with mean use below $\epsilon/2$. Every counted tour has exactly that frequency. A finite initial access path is negligible along repetitions, so the probability lower bound \eqref{d:G:eq:type} applies with $N_r\le\epsilon r$. The lower rate can approach $\Lambda_0$. For any strict gap, choose $\epsilon$ giving an upper factor strictly below $s$, and divide by the assumed service lower rate. The stock statement follows from \eqref{d:G:eq:book}. The argument allows rounds without a probe.
\end{proof}

The frequency bound distinguishes the need to \emph{possess} an operation from the need to \emph{renew} it. For example, take two modes with loop increments $(1,-1)$ and $(-1,1)$, and crossings in both directions that consume one query each but have zero net stock cost because they replenish the query part during service. At each mode make the loop and the crossing separate public actions, each certain to succeed when funded. A balanced mixture of the loops has zero uses. Approximating this mixture along a single lineage requires crossings. A finite store of size $n$ permits blocks of $n$ loops in each mode joined by two crossings. The factor tends to one as the frequency of use tends to zero, whereas a strict ban gives a factor of zero.

In the bearing with independent production and $q,u>0$, zero use instead gives $\Lambda_0=b$. Indeed, the mass of zero-use successes in any row is at most the blind service probability $b$, and the blind plan itself achieves this rate. Every higher sustained factor requires a positive density of paid contacts and hence internal replacements. This conclusion concerns successful paths drawn under the original policy and with their full probability weights.

\noindent\textit{Dependence on the supplied data.} 
A carrier that pays for a measurement but loses the ability to maintain the next sensor must enter a different mode or draw down a finite stock. Restoring a label in memory cannot restore a physical transition. If the store size changes the holding times or the cost of every lookup, compute fixed-size kernels by \eqref{d:G:eq:k}. The lower approximation of \eqref{d:eq:flow} need not survive. For instance, one attempted service requiring one stored unit followed with certainty by its replacement has rate one under passive storage. A compulsory per-period survival $e^{-\lambda M}$ with $\lambda>0$ at size $M\ge1$ changes the supremum to $e^{-\lambda}$. This violates the common-law hypothesis.

For a fixed finite stationary device, the geometric factor from its start is one exactly when uninterrupted service forever has positive probability. Access to a closed stochastic service class gives a positive lower bound at every duration by Proposition~\ref{d:prop:access}. Without such access every reachable service state has a positive path to failure. Finiteness gives a common length $m$ and a lower bound $\delta>0$ on failure within $m$ steps from any such state. Service through $r$ steps then has probability at most $(1-\delta)^{\lfloor r/m\rfloor}$, giving a factor strictly below one. The supremum over finite installations can nevertheless equal one when every fixed installation eventually fails almost surely, as the compulsory withdrawal example in Section~\ref{d:G:sec:one} shows.

\subsubsection{A renewal test when stored capital can be destroyed}\label{d:sec:reset}
A pressure release can empty a whole upstream bin in one stroke. No bounded additive increment represents this for all caps. The following extension also allows partial damage outside the bin, different protected states at restart, correlated service and purging, and changes of drive after a purge.

Fix the actual paid policy. A marked reset, when survived, leaves one of finitely many physical entrance states $\mathcal R$, including its actual residual stock, working records and hidden mode. The event may be invisible to the controller. A reset need not restore the controller. In between, use bounded transfers with the following replay property. A word possible from less stock can be replayed with at least that mass at greater stock, ending with at least the previous stock or at the same reset entrance. Increasing a cap cannot spoil such a path. Any fixed finite path agrees with the unbounded-bin law once no upper wall can be hit. Sufficient conditions are unchanged interior words killed on shortage, monotone clipping, and resets to bounded specified stocks after the actual guarded withdrawals. A beneficial switch of policy at low stock may violate the replay property. We give a separate solution for such switching below.

For a fixed cap $M$ restrict to all reachable states under the \emph{whole} policy. Let $N_M$ be the matrix of surviving transition masses without a reset and $U_M$ the matrix of surviving reset masses into $\mathcal R$. Let $V_M$ insert the corresponding entrance states into the full product. Omit inaccessible entrances, or extend their rows by zero. The primary matrix is $N_M+U_M V_M$. Let $Q_k$ be the unbounded-bin kernel on accessible entrances for first surviving reset exactly at step $k$. Include any entrance accessible for some finite installation. To separate paths without a reset from paths with repeated resets, define their candidate growth factors $d_0$ and $d_1$ by
\[
 d_0=\sup_M\rho(N_M),\qquad
 d_1=\sup\{z^{-1}: z>0,\ \rho(\textstyle\sum_{k=1}^n z^k Q_k)>1\ \text{for some finite }n\},
\]
with empty suprema zero. Initial access can be through other reset edges. This definition uses no asymptotic assumption about the tail of a single unbounded excursion.

\begin{thm}[Renewing a finite store with general reset sequences]\label{loc:core-access-230}\label{d:rS19}\label{d:th:reset}
The exact supremum of finite-installation factors is
\begin{equation}\label{d:eq:reset}
 \Lambda_{\rm reset}=\max(d_0,d_1).
\end{equation}
An unmetered upper factor $R>0$ is retained precisely when $d_0=R$ or the finite polynomial test in $d_1$ succeeds for every $z>1/R$. The supremum is zero precisely when the nonreset products have no reachable cycle and the support of the entrance-to-entrance first resets has no cycle. For a further evaluation of $d_0$, suppose the nonreset words satisfy the additive stock hypotheses of Theorem~\ref{d:th:balance}, with the same bounded ordered transfers, clipping, and fixed word masses whenever amply funded. If each required component can be entered with arbitrarily large paid buffers, apply that theorem to the nonreset words, retaining their original subprobabilities. A fixed small entry suffices if finite paid paths of positive probability can reach these buffers for each required size.
\end{thm}
\begin{proof}\label{loc:core-access-237}
At fixed $M$, $Q_{k,M}=V_M N_M^{k-1}U_M$. Split every path into its initial run to a reset, complete excursions, and a final nonreset suffix. For $z\rho(N_M)<1$, the nonreset series converges and the middle factor is the series of powers of $Q_M(z)=zV_M(I-zN_M)^{-1}U_M$. At a positive $z$ with $\rho(Q_M(z))<1$, all path sums converge. If the root exceeds one, the sum of reset paths from an accessible entrance diverges already at some smaller positive $z$ by continuity. Any such entrance can be reached by a finite prefix. Conversely, if $z\rho(N_M)<1$ and the root of the full matrix exceeds $1/z$, the root of the middle factor must exceed one. Equality would imply convergence at every smaller $z'$ since $Q_M(z')\le(z'/z)Q_M(z)$, contradicting the whole root. These assertions follow also from the finite geometric series and an irreducible positive eigenvector on a maximal block. Access to a nonreset block gives the lower bound $\rho(N_M)$ even if its own first entrance needs a reset.

By replay, $Q_{k,M}\le Q_k$ entrywise, with equality at all $k\le n$ for large enough fixed caps and all entrances accessible together by finite prefixes. If the whole factor at some cap exceeds $t>d_0$, take $z=1/t$. The strict finite-cap excursion inequality persists for a finite polynomial truncation by continuity of finite matrix roots. It then holds for the unbounded coefficients. Conversely, a strict polynomial inequality is realised at some finite cap and forces at least that reciprocal factor by concatenation, including the case in which the nonreset series already diverges. Taking suprema proves \eqref{d:eq:reset}. Strict tests approach a boundary from above in $z$ even if the series diverges exactly at the boundary.

An entrance cycle of positive weight makes a finite polynomial root exceed one for large $z$. Acyclic support is nilpotent. This proves the zero assertion. For the additional additive calculation, first determine access under the whole policy, allowing resets on the entry path. Project an irreducible nonreset block as in Theorem~\ref{d:th:balance}. The inequality $b'-b\le g_e$ gives nonnegative mean input in every coordinate, so its support survives pruning. Conversely, after a paid prefix to a buffer of $Kn$ in every coordinate, capacity at least $2Kn$ lets the counted additive tours of length $n$ restore that buffer. Protect the prefix itself by increasing the capacity if necessary. Its fixed positive mass costs no geometric factor. Replay alone need not supply fixed increments or unchanged word masses. In that case the formula \eqref{d:eq:reset} still uses the reachable $N_M$. An inaccessible filled store can change the answer.
\end{proof}

For a certified polynomial truncation with nonreset row sums at most $c$ and $zc<1$, the omitted row sum after $n$ terms is bounded by $z(zc)^n/(1-zc)$ by geometric comparison. Compare the lower polynomial with the matrix obtained by adding that bound to every entry. This covers strict decisions even near a tail transition if the bound is sufficiently small.
There is also a return-block test for $d_0$ under replay. Use the covered starts of Theorem~\ref{d:th:cover}, with resets allowed during access and forbidden during the counted block. A finite-cap diagonal return lifts from its exact capped stock to a dominating nonreset return without the cap. Its access prefix may lift to a larger stock, which still covers that start. Conversely, a finite cap can contain the access prefix and every counted path from the covered stock for a fixed block length. Replay from the actual entry stock and after each return gives at least the counted mass in every block. The diagonal-root argument therefore gives $d_0$ as the supremum of the block factors, without using additive prices.

For a fixed initial stock, suppose inter-reset words are additive up to clipping, or every reachable finite-cap start has an exact unbounded counterpart. We can then restrict the test to starts reached exactly. For each accessible unbounded state $s$ sum the masses of all nonreset $n$-step returns to the same mode with final stock at least the stock of $s$.

Take the supremum of the $n$th roots of these sums over $s,n$. This equals $d_0$. For the lower bound, fit a whole $n$-step block and its access prefix below a finite ceiling, then repeat. Clipping on subsequent repetitions preserves domination of the lower block by replay. For the upper bound, each finite-cap return to a particular augmented state lifts to such a dominating unbounded path if that exact starting stock is accessible. More generally, if access required prior clipping, begin from the actual larger accessible stock and a return with nonnegative \emph{unclipped net} increments. For additive nonreset words the net is at least zero on the loop, and replay from the same access path is sufficient.

By the cyclic Perron theorem the largest finite root equals the supremum, over powers and diagonal entries, of each entry raised to the reciprocal of the power. Thus the characterisation applies to additive inter-reset transfers with clipping, and to general replay when the required exact starts can also be reached in the unbounded system. It need not extend to an arbitrary stock-dependent map lacking both properties.
Dropping $d_0$ can miss the leading paths. If the sole reset entrance leads to a closed subsystem of factor below $d_0$, applying \eqref{d:eq:reset} there bounds $d_1$ by that smaller factor regardless of the support of $Q_k$. For instance, consider a paid priming step that enables a service mode with a positive loop. If a reset leads irreversibly to a state without service, the system has $d_1=0$ but $d_0>0$.
\subsection{An exact supply threshold for protected decisions}\label{d:G:sec:one}

Consider a device with a single type of expendable input, a pellet. Each period brings a fresh, independent draw from two equally likely loads, hidden from the controller. Section~\ref{d:G:sec:medium} derives this response law for the bearing. With probability $u$ there is an opportunity to use a protected contact. Opportunity flags are independent across periods and independent of all earlier states, the new load and common completion clocks. The opportunity itself carries no information. The best blind action gives service with probability $b>0$. When a pellet is available, a single interrogation consumes it, and the best policy using interrogation gives service with probability $v>b$. The values include preparation and holding losses.

The common preparation can be sampled independently of the opportunity for this representation. No other action improves either value. This last assertion must be checked from the ports, for example by Theorem~\ref{d:G:th:pair} and the binary mark law. For the bearing, the argument follows \eqref{d:G:eq:bv}. Each completed service can make one fresh pellet with conditional probability $q$, independently of the route, the opportunity and the prior stock. Production follows withdrawal. The increments on successful words are therefore $g=R-Q$ with $R\in\{0,1\}$ produced, $Q\in\{0,1\}$ used. There is one public mode up to physically symmetric orientations. Alternatively keep a finite symmetric set of modes with identical laws and bounds. Work is renewed separately by the compulsory service. First take $0<u,q<1$.

\begin{thm}[Supply, frequency and uninterrupted service]\label{loc:core-access-258}\label{d:rG8}\label{d:G:th:scalar}
In this family, for every fixed positive capacity and starting stock, taking the opportunity whenever funded maximises $\Pp(F_r)$ for every horizon $r$. Write $\Lambda$ for the supremum of the geometric factors over finite stores and $q_c$ for the smallest replenishment probability that preserves the unrestricted factor. With $z$ weighting a pellet withdrawal and $1/z$ a receipt,
\begin{align}
 \Lambda&=\min_{0<z\le1}(1-q+q/z)
       \big[(1-u)b+u\max\{b,vz\}\big],                              \label{d:G:eq:scalar}\\
 q_c&=\frac{uv}{(1-u)b+uv}.                                         \label{d:G:eq:qc}
\end{align}
The supremum $\Lambda$ equals the unconstrained factor $C=(1-u)b+uv$ exactly when $q\ge q_c$. In particular $q_c>u$. A mean supply above the ordinary opportunity frequency can still be insufficient to preserve that factor. For a single slot the exact factor is the larger eigenvalue of
\begin{equation}
 K=\begin{pmatrix}
 b(1-q)& bq\\
 uv(1-q)&(1-u)b+uvq
 \end{pmatrix}.                                                      \label{d:G:eq:two}
\end{equation}
A policy unable to use the informative response has factor at most $b$ if every remaining action is blind and no more favourable than the direct choice. Every $q,u>0$ in the stated interior gives a strict gap at a single slot.
\end{thm}
\begin{proof}\label{loc:core-access-274}
Under a fixed sequence of independent opportunity and production flags, attach production flags even to future histories that might never be reached. The probability weight of each success is bounded by $b$ or $v$ according to whether the policy uses a funded opportunity. This can be formalised by extending each successful step with its conditional distribution of surviving internal outcomes, leaving the successful row sum as a multiplicative factor. Zero rows contribute zero. Future flags are independent in this construction. It neither allows their anticipation nor discards the factors for unsuccessful attempts.

The greedy schedule maximises the total number of funded uses on every flag sequence. To see why, let $N$ count uses and $w$ be stock. Relative to any other schedule both $N$ and $N+w$ are initially equal. If the other schedule draws when the greedy schedule cannot, greedy stock must be zero. Dominance in $N+w$ then implies that the greedy schedule already leads by at least one in $N$. After the draws $N+w$ is unchanged. With common arrival $R$ and cap $M$, the new sum is $\min(N_{\rm new}+M,N_{\rm old}+w_{\rm old}+R)$, preserving dominance. Thus $b^{r-N}v^N$ is maximal under greedy operation. A response attaining each local bound realises this product of row factors. The argument allows arbitrary contingent policies, with privately retained data, whenever the local caps hold given the boundary history and the flags have the stated law.

For a single public mode the price formula \eqref{d:eq:dual} has $z=e^{-\theta}$. A feasible positive increment from a blind service with production allows a small share of every word in a balanced flow. No pruning occurs. The two possible opportunity decisions give \eqref{d:G:eq:scalar}. For symmetric publicly observed modes a constant mode price gives the same upper bound. The greedy policy gives the same stock law regardless of the labels, so the one-mode lower bound applies. In particular, no externally supplied ring is needed for this optimum.

Below $b/v$ the expression decreases with $z$. On $[b/v,1]$ put $A=(1-u)b$, $D=uv$. Expanding gives
\[
 A(1-q)+Dq+D(1-q)z+Aq/z.
\]
It is minimised by clamping $\sqrt{Aq/[D(1-q)]}$ to this interval. The upper endpoint first minimises it at $q=D/(A+D)$, giving \eqref{d:G:eq:qc}. In the middle range the factor is $(\sqrt{A(1-q)}+\sqrt{Dq})^2$ and at the lower endpoint it is $(1-q)b+qv$. The lower endpoint applies for $q\le ub/[(1-u)v+ub]$. Since $v>b$, $q_c-u=u(1-u)(v-b)/C>0$. Among unconstrained successful paths the probability weight of an opportunity is $uv/C$. This explains the higher critical supply.

With an empty slot, service is blind. A full slot stays full if the opportunity is missed. A used pellet is replaced only on actual production. These cases give \eqref{d:G:eq:two}. The matrix is positive with first row sum $b$ and second row sum $C>b$. Multiplying by its strictly positive left Perron vector shows the root lies strictly between those sums. For $0<u,q<1$, any starting stock can reach full stock by successive blind services with production and no opportunity, each of positive probability. Access therefore costs no geometric factor at that cap. If $q=0$, a finite initial fill only gives finitely many uses and the rate is $b$. If $q=1$, one slot suffices after at most one blind start. If $v\le b$, declining the trial is optimal by the same product argument, provided a blind choice remains available.
\end{proof}

The finite-slot rule also determines the actual costs. At cap one, starting with law $\nu$, expected queries through $r$ attempted periods equal $\sum_{t=0}^{r-1}\nu K^t (0,u)^{\mathsf T}$ when the flag and debit precede common failure. If common failure can precede the debit, multiply by the probability of surviving to that point. Expected pellets made before overflow equal $q\sum_{t=1}^r\nu K^t\one$. Read costs, leak and wasted excess belong in \eqref{d:G:eq:k}. For an example with $\Lambda=1$ in which every finite device eventually fails, require a withdrawal of one unit per period. After each successful period, independently replenish the store with zero or two units with equal probability. No blind path is available. The normalised flow with mean zero has $H_p=0$. Every finite bin empties on a long enough dry spell, and disjoint such blocks occur almost surely.

\subsubsection{A second prediction about replenishment}

In the bearing, $u=.5$, $v=.833568$, $b=.48$ give $q_c=.416784/.656784$ or about $.63458$. With $q=.60$ the minimiser is interior. The supremum over finite stores is about $.655953$, below $.656784$, although average production exceeds the ordinary opportunity probability. With one slot the factor is about $.606035$. For the one-slot matrix, $t$ is its trace and $d_0$ its determinant. The larger eigenvalue $\Lambda_1$ follows from
\[
 t=b(1-q)+(1-u)b+uvq,\quad d_0=b^2(1-q)(1-u),\qquad
 \Lambda_1=(t+\sqrt{t^2-4d_0})/2.
\]
The calculation requires the frequency of live opportunities per attempt and gross conditional production before overflow. A positive measured average net supply on selected successful trajectories cannot replace the physical $q$.

\begin{figure}[htbp]
\centering
\includegraphics[width=.9\linewidth]{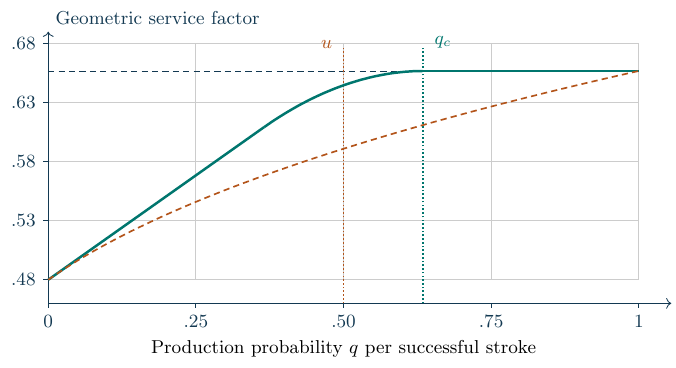}
\caption{Exact scalar factors for $u=0.5$, $v=0.833568$ and $b=0.48$. The solid curve gives the supremum over finite stores, the lower dashed curve the single-slot root and the horizontal dashed line the unrestricted factor. The vertical guides locate $u$ and $q_c$.}\label{d:G:fig:threshold}
\end{figure}

Figure~\ref{d:G:fig:threshold} shows the interval of production probabilities for which ordinary supply exceeds the opportunity frequency $u$ but does not restore the unrestricted factor. Even above $q_c$ one slot generally falls short.

This threshold is invariant for all plants with the one-mode flag law and the two attainable service values. If an opportunity is a reliable external cue, $b$ is no longer the same on both branches. If only a correct tested replacement can synthesise a fresh pellet, the independence of $R$ fails. For example, with $q=1$ after a tested service and zero after a blind service, an empty slot can remain empty forever. Using only the production probability measured on tested services would then predict full performance from an empty slot in error. Use the actual joint edges in \eqref{d:eq:flow}. Neither C nor X has been assigned this special independent supply law. Their actual ordered returns support \eqref{d:G:eq:k} and their covered compulsory choices support \eqref{d:G:eq:dose}. Inferring an independent $q$ from their reported survival numbers would discard the producer mechanism.

\section{Timing, re-engagement and replenishment}\label{d:block:15}
Two clocks govern the inlet. Opening the instrument consumes a stored unit before a new unit can arrive. A missed opening can leave passive service intact. The following recurrences keep that service in the count while tracking whether another opening is possible. They also show what changes when the drive that supplies the unit has memory.

\subsection{Supply at the inlet of the learned instrument}\label{d:sec:scarcity}
\subsubsection{A physical connection and a bypass}\label{d:sub:bypass}

Use an insulating collar between the operating positions and the pressure inlet to the active cavity. An impulse transmitted along a connected series of dry contacts admits a pulse to the cavity. Every required active transmission must traverse that collar. No dormant wire, shell or spent material can apply a terminal force. The physical clock can close the gap at each common slot, but it conveys neither the load sign nor a preselected detent. During initial compression a wet drive can supply the linear work and raw reactants for the finite training schedule through connected contacts. Wet material is then spent and flushed. There is no wet access at a later demand. Once the contacts dry, three rules govern the supply.

\begin{enumerate}
\item[\textup{(i)}] A flow face is arrested before exposure if a clock rings by $t_u$, with probability $u=1-e^{-\lambda_u t_u}$. The clock in the shielded port is independent of the sign and of the noise in all subsequent experiments. At most one trapped strained pellet can discharge against the arrested face. The displacement opens the entire powered port for the scheduled frame. A shutter admits no further opening until the next period. The single discharge is irreversible before any powered observation. The protected program still incurs all its usual work and measurement costs. The pellet supplies the pressure to open this inlet. Charge the contact and its check in the padded budget of every active program. The shielded flag carries no incidence-angle or load information.
\item[\textup{(ii)}] A wet primer can trap at most one pellet, with probability $\gamma_0>0$ from a local clock during the initial charge. For later supply a rough side recess catches a raw unit before its shutter with probability $q=1-e^{-\lambda_q t_q}$. It does not store raw units between periods. Only a terminal impulse from the actually operating wall, or the two maintenance strokes through a series linkage in $\ex$, compresses the unit into a usable pellet. The recess and incoming clock are isolated from the chemical, electrical and observation ports. The output emerges \emph{after} the withdrawal. Given the service history through the current period, capture therefore follows the stated independent Bernoulli law, even after a bypass. If the recess is absent or the compression linkage is severed, $q=0$. Credit the produced unit even if it then spills. No power goes back to the just-completed assessment.
\item[\textup{(iii)}] Let $W_p$ cover the sum of useful stored energy and compression and delivery losses, and $W_o$ cover opening and recoil. Choose compressed energy at least $W_o$ with any excess at release dissipated. Increase the incident terminal packet by $W_p$ in $\cat$, or use a separately accounted mechanical output of the maintenance process in $\ex$. For the latter, take $W_p$ less than the two maintenance debits in common units, and divert that much mechanical work before thermalisation only on actual payment by both members. No work returns to a member store. The useful pellet energy is the sole recovered credit $W_{\rm rec}$ from the two debits in \eqref{d:eq:work}. It cannot exceed $W_p$ or be used twice. The rest is heat. Compress, quench or dump on the same clock, so the final action law does not depend on the capture. Store a compressed unit in a hard pocket. With several passive wells use the bounded access and overflow law of Section~\ref{d:sec:flow}, holding capacity fixed before the horizon limit. A pocket with one well requires no assumption about scaling.
\end{enumerate}

\noindent\textit{Dry bypass.} 
A nonarrested surface, an empty slot or a physically bypassed discharge leaves the detent and incumbent mechanically fixed. There is no trial in this branch. The two repairs and wall demand, or the two maintenance obligations and routing lottery, are still required. A separate hold position of the same drive supports the fixed old contact. It can do no work on the output latch. In both positions, budget for the standing debit, including memory retention. During the passive exposure, leave the protected data stationary, with no pending diagnostic or new record. The episode clock advances on actual calls. No law changes across calls, and a fresh sign is drawn independently at each demand. Thus the absence of an intervening fit does not invalidate the stationary response table.

The return mechanics matter because even a single unpaid reset would change the result. In $\cat$ the passive branch does not open a spare or use a spacer. The end stroke supplies the reserve for the next interval. Give the incident packet a further fixed exportable work share larger than the maximum passive deficit, including both repair costs, leak, automatic refill and the single closing stroke. An overflow gate clips to the ordinary cap on the \emph{successful passive} stroke alone. This is a separate passive inlet closed mechanically on the active path. It operates after the scored service and cannot pay for that service.

The old stop faces press the two latches back to their prepared positions at that stroke, with the next paid impact at entry. A failed stroke earns neither restoration nor service. In $\ex$ use actual export after measurement and the next passive split as in \eqref{d:eq:x}. A prepaid deterministic closing motion clears the passive exposure latch. Include its elapsed time and any mandatory survival in the service interval. These are storage, latch and feed laws of the added bypass. Every active call of the protected program still pays for any refill. An alternative with a stochastic closing loss is treated below.

In a homogeneous lane use a symmetric sign clock, sign-independent body kinetics and a fixed passive deadline with no unnecessary motion. From a calibrated state with installed tip and detent aligned, let $b$ be its actual blind service probability. In the reference experiment without additional switching, it is
\begin{equation}\label{d:eq:b}
 b_\cat=g_b C_R\{V(k_H)R_{50}R_5+V(k_L)R_{50}R_3\}/2,\qquad
 b_\ex=g_b R(0;t_b)/2 ,
\end{equation}
where $g_b$ is the product of other compulsory passive survival and completion factors, charged exactly once. Use the actual switched-law value in all formulas. It is the same at either aligned sign by sign symmetry and differs from \eqref{d:eq:b} by at most $1-e^{-\alpha_s D}$. In $\ex$ the sign at loading fixes the routing requirement. In $\cat$ an unaligned fixed pair gives a strictly smaller value for sufficiently slow switches, since at zero switch the gap is $g_b C_R R_{50}(V(k_H)-V(k_L))(R_5-R_3)/2>0$. Use the same or less favourable passive hazard and preparation on damaged ports. Consequently, $0<b<.51$ and the probability of continued service after permanent disabling is bounded above by $b^r$. A simple passive lane attains $b$ when aligned. Its initial random detent can align with its tip with positive probability. There is no precommitment action on the dry branch that can select a site in response to a load.

The passive branch therefore has the exact return kernel $bI$ on the active boundary data, apart from the independent added store. The work and impacts have actually occurred. Inert ageing counters may be omitted only if their values affect no future call. A passive period with required surveillance, a changing unknown law or substrate wear may violate this identity. In that case retain the actual passive matrix in \eqref{d:eq:flow}. In the continuously enabled limit $u=q=1$ with a full slot (a deterministic mechanically filled variant), the powered projection on every attempt is exactly the protected program. At $u,q<1$ the original bounds refer to funded calls. We calculate the service probability before observing the flag.

\subsubsection{Tracking stock and the working state together}

Define $A$ as the substochastic matrix on instrument returns of a powered call, before counting the separate production outcome. We distinguish two choices of return event.
\begin{description}
\item[Verified paths.] Use the verified $A=K=(K_0+K_1)/2$ of Lemma~\ref{d:lem:finite}. For passive services keep the intact covered state. This submeasure counts every actual trial, correct response, admitted record, restoration and cost on the verified paths. It is used for a lower bound. The hardware cannot use the unobservable truth flags when making a decision.
\item[Operative paths.] Use $A$ for the actual serviced re-engagement of the armed instrument, including any successful re-engagement on a misleading observation. Physical release of the next cycle requires completed cleanup, engagement receipts, payable operation, the actually retained stable and route segments, empty shells, and all measured guards. A late or incomplete closure can leave the power contact open on subsequent demands while the passive load path still works. In the sharp example, give the closing pin a single cooling interval. A missed re-engagement freezes it open, with direct operation thereafter. This is a physical specialisation of the obstruction branch of \eqref{d:vtag:50}. Use the observed movement and installed tip comparison in $\cat$. A misseated contact cannot close the occupied-position latch. The latch detects actual seating relative to the old contact, never agreement with the hidden load.
\end{description}
Use the actual powered rows in \eqref{d:eq:A}. For operative service, also retain the physical transition to service with a disabled instrument. The bounds hold with the same lower and upper constants, although their roots need not agree.
For the lower spectral bound, iterate the row inequality. On operative exits let $E$ be the service matrix into disabled physical states, including late losses of readiness. Only subsequent survival on those states matters. Their service matrix $D_{\rm off}$ has row sums at most $b$. For a terminal delay that precludes the next service, include a zero row. The choice of irreversible cooling is useful here. If re-engagement is possible after an unsuccessful attempt, include it in the full matrix of Section~\ref{d:sec:finite}. The permanent-loss estimate then ceases to apply.

From a funded start, the single-demand version of Theorem~\ref{d:G:th:build} follows directly. The joint probability of passive service without an opportunity is $(1-u)b$. The powered term is at least $u l_i$, including the complete preparation and response, and $u q l_i/2$ is a lower bound for a renewed correct turn. This uses the joint bound \eqref{d:eq:k} for the whole powered branch in place of splitting it into conditionally independent factors. In particular, the cost of preparing and observing an alternative cannot be charged to the passive path, and these events cannot be sampled conditionally on later service.

\begin{lem}[Finite powers with reducible or periodic blocks]\label{loc:physics-costs-43}\label{d:rS24}\label{d:lem:order}
Let $P$ be a finite nonnegative matrix and $\nu$ any nonzero real initial row. Restrict to states reachable from its support. Let $\lambda>0$ be the largest component root and $k$ the greatest number of maximal components along a directed path in the component graph. The quotient $\nu P^r\one/[(1+r)^{k-1}\lambda^r]$ has a finite limit $c_j$ along each residue $j$ modulo the least common multiple of the maximal component periods. All $c_j$ are positive for a nonnegative initial row. In general the following positive two-sided estimate holds exactly when every $c_j>0$.
\begin{equation}\label{d:eq:finite}
 \nu P^r\one=\Theta((1+r)^{k-1}\lambda^r).
\end{equation}
For the estimate in absolute value, the exact condition is $c_j\ne0$ for every $j$. Zero reachable root implies eventual zero for every row supported on the reachable set.
\end{lem}
\begin{proof}\label{loc:physics-costs-50}
If every root is zero, the component graph consists of loopless singletons, so $P$ is nilpotent. Otherwise start with a nonnegative row. For a nonzero irreducible block, a positive right eigenvector bounds the row sums of each power above and below by constant multiples of the corresponding power of its root. A zero component is a loopless singleton. Sum over the finite ordered component paths. After division by $\lambda^r$ each subcritical block has summable time weights and the remaining duration can be divided in at most $O((1+r)^{k-1})$ ways. For the lower bound, fix a path with $k$ maximal blocks, fixed positive connecting paths and fixed entry and exit states. In each of the first $k-1$ maximal blocks add a loop at its entry of length a sufficiently large multiple of all the periods.

The corresponding power restricted to the cyclic class is primitive, so its normalised diagonal is bounded below for all those large multiples by Perron--Frobenius convergence. Take each added length in $[r/(4k),r/(2k)]$ and spend the remaining time in the last block, whose total row sum has the uniform lower bound at every length. Distinct crossing times count disjoint paths. With $k=1$ the final row bound suffices. The last argument does not assert an all-length lower bound for a prescribed endpoint in a periodic block.\par For a signed row the preceding upper estimate applies to $|\nu|P^r\one$ and bounds the absolute value. Let $d$ be the common period multiple. Every peripheral eigenvalue of the reachable restriction is $\lambda$ times a $d$th root of unity by the cyclic decomposition of its maximal blocks. For each $0\le j<d$, the generating function for $\nu P^{dm+j}\one/\lambda^{dm+j}$ in $m$ is $\lambda^{-j}\nu P^j(I-zP^d/\lambda^d)^{-1}\one$. The only possible pole on the closed unit disc is at $z=1$. Expanding its principal part $\sum_{h\ge1}a_{jh}(1-z)^{-h}$ gives coefficients $\sum_h a_{jh}\binom{m+h-1}{h-1}$ plus an exponentially small remainder, since the remaining rational function is analytic on a larger disc. The upper estimate forces $a_{jh}=0$ for $h>k$. Thus $c_j=a_{jk}/[d^{k-1}(k-1)!]$, taking missing terms as zero. The earlier lower estimate forces strict positivity for a nonnegative row. Since there are finitely many residues, both equivalences follow. Cancellation can occur even for $P=I_2$. With $\nu=(1,-1)$ the sequence vanishes although $\lambda=k=1$.
\end{proof}

For capacity $M$ let $f_h$ be the column of continuation values at stock $h$. The operator $L$ averages over production at the end of the period. Define $(Lf)_h=(1-q)f_h+qf_{\min(h+1,M)}$, $h=0,\ldots,M$. On the re-engaged block the greedy rule gives
\begin{equation}\label{d:eq:T}
 (\Tcal_M(A)f)_0=b(Lf)_0,\qquad
 (\Tcal_M(A)f)_h=(1-u)b(Lf)_h+u A(Lf)_{h-1}\quad (h>0).
\end{equation}
Add $uE$ on positive rows for actual service into disabled states with matrix $D_{\rm off}$ of row sums at most $b$. Here $E$ is conditional on deployment. Use the actual spent work and subsequent stock there as well when needed. Let $v=\rho(A)$ on reachable powered rows. By iteration of \eqref{d:eq:A}, $l_i\le v\le D_i$.

\begin{thm}[Supply threshold for a learned state]\label{loc:physics-costs-63}\label{d:rS25}\label{d:th:ind}
For every integer capacity $M\ge0$, $0<u,q<1$ and $l_i>b$, using every funded opportunity maximises the probability of return at every horizon among timings of the \emph{given} program. From any initial stock the return probability has order
\begin{equation}\label{d:eq:poweredorder}(1+r)^{k-1}\lambda_M(v)^r\end{equation}
where $\lambda_M(v)=\rho(\Tcal_M(v))$ for the scalar substitute in \eqref{d:eq:T}. For $M\ge1$ take $k$ from $A$ as in Lemma~\ref{d:lem:order}. At $M=0$ take $k=1$ and $\lambda_0=b$, with exact return $b^r$. From operative starts, this order gives an upper bound on primary service for every timing policy and a lower bound for the greedy policy. The strict bounds in \eqref{d:eq:one} apply at all positive capacities. The supremum includes zero capacity.
\begin{align}
 \Tcal_1(v)&=\mat{b(1-q)&bq\\uv(1-q)&(1-u)b+uvq},\qquad b<\lambda_M(v)<C_v=(1-u)b+uv,\label{d:eq:one}\\
 \sup_{M<\infty}\lambda_M(v)&=
 \min_{0<z\le1}(1-q+q/z)\{(1-u)b+u\max(b,vz)\},\label{d:eq:sup}\\
 \sup_M\lambda_M(v)=C_v &\quad\Longleftrightarrow\quad
 q\ge q_c=\frac{uv}{(1-u)b+uv}>u .\label{d:eq:qc}
\end{align}
\end{thm}
\begin{proof}\label{loc:physics-costs-75}
At $M=0$, $(Lf)_0=f_0$ and \eqref{d:eq:T} reduces to $bI$. Every arrival spills. No deployment or exit through $E$ is possible. This gives the stated value and shows why $b<\lambda_M(v)$ cannot extend to zero. Now let $M\ge1$. For the analysis, assign potential flags even after failure. With identical flags, let $N$ be uses and $h$ stock. Greedy dominates every other timing in both $N$ and $N+h$. If the competing policy draws when the greedy policy cannot, the greedy stock must be empty, implying that the greedy policy previously led by at least one in $N$. After the draws and arrival $R$, the second quantity is $\min(N_{\rm new}+M,N_{\rm old}+h_{\rm old}+R)$. This proves both inequalities by induction. A fixed sequence of $j$ uses in $r$ periods gives the vector $b^{r-j}A^j\one$, increasing with $j$ by \eqref{d:eq:A}. For a contingent decision, fix the future flags but not trial outcomes. Conditional on the first action, induction bounds the remaining probability at each successor by that of the greedy continuation. Its count depends only on remaining flags and stock. Multiplication by the first nonnegative matrix therefore gives the vector for that action followed by the greedy policy. The count comparison bounds this vector above by the one obtained by applying the greedy policy from the outset. This also handles choices based on hidden-state posteriors.

Order the blocks of $A$ topologically. Over each irreducible powered block of root $s>0$ the product with stocks is irreducible. Fill by blind steps, move through powered edges with replacement, and finish with enough powered steps without replacement to hit the required lower stock. A cycle through the target makes the latter walk long enough. The tensor product of its positive right vector with the right vector of $\Tcal_M(s)$ gives eigenvalue $\lambda_M(s)$ by substitution. The scalar chain is irreducible. Multiplying the strict entry increase in $s$ by positive left and right vectors proves strict increase of its root. The row sums at $v$ give the strict bounds in \eqref{d:eq:one}.

Loopless powered singletons have within-block row sums at most $b$. Each crossing between blocks can be made with replacement at full stock. The maximal path count $k$ is therefore unchanged. Blind self-loops make each maximal stock block primitive and yield the same lower bound in order even when the final slot must be full. Apply Lemma~\ref{d:lem:order}. First exit at $t$ into disabled service costs at most a constant times $t^{k-1}\lambda_M^{t-1}b^{r-t}$. Summing this geometric convolution preserves the order, including an exit at $r$.
\[
 \sum_{t=1}^r t^{k-1}\lambda_M(v)^{t-1}b^{r-t}
 \le r^{k-1}\lambda_M(v)^{r-1}/(1-b/\lambda_M(v)).
\]

The upper bound for primary service allows the controller to revise its timing after each observation. Let $g_n=\Tcal_M(A)^n\one$ and put
\[
 U_n=g_n+\sum_{j=0}^{n-1}b^j g_{n-1-j}.
\]
At a funded opportunity the live deployment row dominates bypass on every $g_n$ by the count comparison. It therefore dominates on $U_n$. Grant the controller the full physical state. If $U_n$ bounds every $n$-step service continuation, then its first action followed by optimal service has value at most
$\Tcal_M(A)U_n+b^n\one=U_{n+1}$, since any immediate exit has mass at most one with each remaining disabled step bounded by $b$. The initial value is $U_0=\one$. Thus the displayed convolution is an upper bound for all policies while $g_n$ is attained as a return value. A terminal sequence of $M$ no-offer receipts has probability $((1-u)qb)^M$ and fills the store from every stock. This proves a lower bound of the same order when the terminal stock must be full.

In the scalar problem, one plan always skips and the other acts whenever offered a funded opportunity. The increment is $R-Q$ for production $R$ and charged use $Q$. Positive passive production permits a feasible mixture with positive flow on every word. Theorem~\ref{d:th:balance} with $z=e^{-\theta}$ gives \eqref{d:eq:sup}. The comparison just proved attains the timing optimum without installing any scalar approximation in the learner. Any initial stock can reach full by passive steps of positive probability. Below $b/v$ the objective decreases. Above it put $a=(1-u)b,c=uv$. The expression is
\[
 a(1-q)+cq+c(1-q)z+aq/z .
\]
Clamp $\sqrt{aq/[c(1-q)]}$ to $[b/v,1]$. The value is $(1-q)b+qv$ at the lower end, $(\sqrt{a(1-q)}+\sqrt{cq})^2$ in the interior and $a+c$ at one. The upper endpoint is a minimiser exactly when $q\ge c/(a+c)$. Subtraction gives $q_c-u=u(1-u)(v-b)/(a+c)>0$. The \emph{powered} probability in the unmetered continuing flow is $uv/C_v$. Using the raw opportunity probability $u$ would ignore this selection.
\end{proof}

\subsubsection{What changes at full storage?}

At full capacity, a new receipt may spill if the system waits. Acting now makes room for that receipt but also exposes the mechanism to damage. The next comparison includes the service that remains possible after such damage.
\begin{prop}[When to act if service can continue after disability]\label{loc:physics-costs-103}\label{d:rS26}\label{d:prop:cap}
Take $u>0$ and $0<b<l_i$ as above. The vector $e_j=E D_{\rm off}^{j-1}\one$ gives the probabilities of service through period $j$ conditional on deploying now, counting only paths that enter a disabled state at the first step. Normalise by the passive factor to obtain $d_j=e_j/b^{j-1}$ and write $\Delta_E=\sum_{j\ge1}\|d_j-d_{j+1}\|_\infty$ for the total variation of this sequence. Let $f_0=\one$ and let $f_r(h)$ give the probabilities of service over $r$ periods from stock $h$ under the rule that uses every funded opportunity. Write $H_r(h)$ for the gain from using the present opportunity instead of bypassing it, with greedy timing thereafter in both cases. Put $H_r(0)=0$ and for $h>0$
\[
 H_r(h)=A(Lf_{r-1})_{h-1}+e_r-b(Lf_{r-1})_h .
\]
In this timing problem, the greedy policy is optimal for every horizon and every starting state precisely when all these gains are nonnegative in every state. Sufficient conditions are constant $d_j$, or $q l_i\ge b$ and $\Delta_E\le l_i-b$.
\end{prop}
\begin{proof}\label{loc:physics-costs-110}
The first decision is between the two terms being subtracted. Nonnegative gain and optimality of the suffix suffice by induction. At a start with negative gain, a fixed alternative first decision followed by the greedy policy improves the value without requiring observation of a hidden state. This proves necessity for a claim that is uniform over starts. For a fixed prior on hidden states, the comparison must use the available observations.

One has $f_r=b Lf_{r-1}+uH_r$. Write $Y=Lf_{r-1}$. At $h=M$ a receipt after bypass spills, but a withdrawal first makes room for it. Direct substitution for $1\le h\le M$ therefore gives
\begin{align}
 H_{r+1}(h)={}&(1-u)b(LH_r)_h+uA(LH_r)_{h-1}
       -b^r(d_r-d_{r+1})\nonumber\\
 &+\Ind{h=M}\,bq A(Y_M-Y_{M-1}).\label{d:eq:wall}
\end{align}
Indeed $(LY)_{M-1}=(1-q)Y_{M-1}+qY_M$, while taking a shifted value after clipping a full bypass gives only $Y_{M-1}$. Omitting the final term would incorrectly interchange a shift and clipping at the upper boundary. It need not vanish even with one slot. For example $f_1(1)-f_1(0)=uH_1(1)>0$ gives $Y_1-Y_0=(1-q)uH_1(1)>0$ at the next use of this difference.

We prove monotonicity of $f_r$ in stock together with nonnegativity of $H_r$. The base $f_0$ is constant and $H_1(h)\ge(l_i-b)\one$ on positive stocks. If $f_{r-1}$ is increasing, the last term of \eqref{d:eq:wall} is nonnegative. Given $H_r\ge0$, compare $f_r(1)$ with $f_r(0)$ by the bypass value. On consecutive positive stocks use $(1-u)bY_h+u A Y_{h-1}+u e_r$, which is increasing. For $H_{r+1}$ the positive part on the first line has row sums over positive stocks at least $(1-u)b+u q l_i$. If $d_j$ is constant this suffices. Otherwise divide by $b^r$ and use $q l_i\ge b$. Iterating the minimum over positive stocks and states yields a lower bound $l_i-b-\sum_{j\le r}\|d_j-d_{j+1}\|_\infty\ge0$. This closes both inductions.

With passive disabled factors $b,b',0$ ($0<b'<b$) or $b,0$, the normalised columns decrease. At most two types decline. Summing their decreases gives $\Delta_E\le2\|E\one\|_\infty\le2(D_i-l_i)$. This verifies the condition in the examples below. At $q=0,u=1,M=1,D_{\rm off}=0$, the two-period service probability is $b(A\one+E\one)$ with waiting and $bA\one$ with immediate deployment. This is a strict counterexample when exit has positive probability and persists by continuity for small perturbations.
\end{proof}

\noindent\textit{Boundary regimes and funding.}  At $q=0$ at most $M$ deployments are possible. Even granting success on them gives at most $b^{\max(r-M,0)}$ by induction on remaining stock and steps. At $u=0$ all service is passive. At $q=1$ a full slot suffices. At $u=1$ and $M\ge1$ the two stocks zero and one give root $(1-q)b+qv$ by direct multiplication and each higher diagonal block has root $qv$. If $A\one\le b\one$, reversing the count comparison proves that bypass is optimal for the return event.

\subsubsection{Paying for the next attempt immediately}\label{d:I:sub:strict}

An instrument can retain its records and finish a service with an empty pellet slot. Even if a passive refill is possible later, the next attempt remains unfunded at that instant. We apply three stricter tests to the same physical paths. Use either matrix $A$ in \eqref{d:eq:A}. For a matched history with a covered certification on every deployment use $K$.

\begin{prop}[Immediate renewal]\label{loc:physics-costs-132}\label{d:rI7}\label{d:I:prop:strict}
Begin with positive stock under the hypotheses of Theorem~\ref{d:th:ind}. Keep the pressure, operative return, protected records and other physical tests throughout. In addition, require at least one usable pellet at \emph{every} boundary after entry.
\begin{enumerate}
\item[\textup{(i)}] With the unmodified greedy opening rule, restrict \eqref{d:eq:T} to positive stocks by deleting the empty row and column, without redistributing any weight. The one-slot factor is $(1-u)b+u q v$. Over fixed finite capacities its supremum is
\begin{equation}\label{d:I:eq:tight}
 \lambda_{\rm now}(v)=\inf_{0<z\le1}(1-q+q/z)\{(1-u)b+uvz\}.
\end{equation}
It first equals $C_v$ at the same $q_c$ as \eqref{d:eq:qc}. Below $ub/((1-u)v+ub)$ it is strictly below \eqref{d:eq:sup}.
\item[\textup{(ii)}] If admission may reserve the last pellet by bypassing, the supremum over finite capacities with the strict positive-stock condition is precisely \eqref{d:eq:sup}. Such a plan does not satisfy a demand requiring immediate deployment on every opportunity.
\item[\textup{(iii)}] With one slot and a \emph{funded powered response required on every demand}, the exact returned kernel is $u q A$ and its rate is $u q v$. The one-slot kernel requiring a funded correct turn every time is $u q A^+$. In particular, conditional on entry, its mass is at least $(u q l_i/2)^r$ on the unconditioned fair inputs.
\end{enumerate}
\end{prop}
\begin{proof}\label{loc:physics-costs-144}
A last-slot deployment without production ends at zero. Its service remains in $P_\omega$, but its mass is lost for the strict test. With one slot, the only qualifying terms are the blind self-loop on no opportunity and $u q A$. This proves the first finite assertion. For larger capacities the positive-stock counterpart of the component proof in Theorem~\ref{d:th:ind} again gives the scalar root with $v$. Shift stock down by one, so $h=1$ is zero reserve. A deployment followed by production is still allowed there because its actual opening was paid from the last pellet. In the shifted coordinates a $-1$ word is killed at zero reserve.

A zero-net word is permitted. This gives a bounded bin with the interior word law and termination on shortage as in Theorem~\ref{d:th:balance}. Positive and negative increments have positive mass since $0<u,q<1$. There is one plan, with forced deployment on an opportunity. Its priced sum is \eqref{d:I:eq:tight}. No anticipation of production occurs. In the failed branch the pellet was actually spent. The minimisation uses the same square root as in Theorem~\ref{d:th:ind}, now with no lower clamp. When that square root is below $b/v$ strict convexity in $z$ gives the strict gap.

For the second assertion, the unconstrained upper bound still applies. In a bin of capacity $M+1$, use the first $M$ slots as in \eqref{d:eq:T} and protect the final unit. The input before a deployment is independent of the reserve. After the shift, we recover the unrestricted $M$-slot process, including spillage and bypass when empty. A mechanical stop at a given depth or an occupied-position bit implements the check. Charge the corresponding contact within the same padded slot in both comparisons. The proof uses one additional paid unit and takes the supremum only after the duration limit. No finite store attains either supremum in this regime. For the strict greedy rule take a minimiser $z$ in \eqref{d:I:eq:tight} and apply the scalar stock matrix to $f(h)=z^{-h}$. The row ratio is at most the priced sum, with strict loss at one pellet because a downward move is killed. For the unrestricted greedy rule use the minimiser of \eqref{d:eq:sup}. If $z<1$, spillage gives a strict loss at full stock on a passive arrival. If $z=1$, the empty row has sum $b<C_v$. In both cases the positive left Perron vector of the irreducible finite stock matrix makes the root strictly smaller than the supremum. The unrestricted bound also excludes finite attainment under reservation.\par Finally, admitting only the successful full-to-full powered edges gives the two kernels of the third assertion directly. Equation~\eqref{d:eq:A} applies on every continuation.
\end{proof}

For the first test with one slot, weighting the powered turns replaces $A$ by $A-(1-z)A^+$ in $(1-u)b I+u q A$. Every dominant component contains an internal marked edge by \eqref{d:eq:A}, so the frequency argument below applies there too. If the third test is used on every deployment, a marked turn consumes an actual previous unit, changes the function and leaves the next complete attempt funded. No empty-stock interval is needed for either result.

\subsubsection{Frequency of renewed physical changes}
On a working one-slot path, assign the mark $J=1$ precisely when a powered $A^+$ transition occurs \emph{and} the successor compresses a new unit. A stay with production, a consumed load, an unsupported test and a transfer without re-admission all receive zero. At $\cat$ deleting the rear contact before shear leaves the old seal operative. Deleting the newly seated word after shear opens the sole pressure path. This is the word assessed in the trial, and its different tip changes \eqref{d:I:eq:chem}. It supplies the projecting end for the new spacer. At $\ex$ mark the paid, protected change in the routing function, maintenance on the indicated split and actual compression by the pair. Neither member undergoes a material replacement. With one slot, the new pellet always fits on this edge.

\noindent\textit{Counting expenditure.}  With stock states ordered from zero to one and entry $\xi$, the mean number of attempted discharges from operative states is $\sum_{t=0}^{r-1}\xi\Tcal_1(A)^t(0,u\one)\tr$ with the last column understood in stock blocks. Include the failing attempt. If every success produces with probability $q$, expected gross output is $q\sum_{t=1}^r\nu P^t\one$ including spill. A disconnected producer requires its own conditional production column. These identities follow by summing conditional indicators at the corresponding pre- and post-service times.

A shutter before the debit multiplies the debit by its probability of being reached. Include unsuccessful acquisitions and failed retests in the consumption ledger. At $q=0$ a passive start has rate $b$. Comparing roots alone cannot decide the optimal finite-horizon timing.

\begin{cor}[Renewed physical changes]\label{loc:physics-costs-161}\label{d:rS27}\label{d:cor:marks}
With one slot and deployment at every funded opportunity, assign the mark $J=1$ precisely on a correct powered turn in $A^+$ with fresh production. For the verified and operative starts of Lemma~\ref{d:lem:finite}, a full endpoint with at least $\kappa r$ marks has the order of Theorem~\ref{d:th:ind} for some $\kappa>0$. The fraction with fewer marks on the corresponding long paths is exponentially small, including primary service on operative starts.
\end{cor}
\begin{proof}\label{loc:physics-costs-164}
Replace the full-to-full block by itself minus $(1-z)u q A^+$, $0<z<1$. Every maximal component of $A$ has an internal marked edge. Otherwise its internal row sums would be at most $1-l_i/2<l_i$. The marked stock matrix has unchanged support and strictly smaller root on every dominant block by the positive eigenvector comparison. Write $\lambda_z<\lambda_1(v)$ for the new maximum. The root for service after disabling is at most $b$. The mass with at most $\kappa r$ marks is at most $z^{-\kappa r}$ times the weighted mass. Take $z=1/2$ and $0<\kappa<\log(\lambda_1(v)/\max(b,\lambda_z))/\log2$. Lemma~\ref{d:lem:order} and the full-end lower bound prove the claim. With oldest-first retention on overflow, the next discharge after each mark uses its actual pellet. At most the last mark is lost if actual reuse is required. Decrease $\kappa$ slightly for this requirement.
More explicitly, append the paid exit and disabled matrices to the discounted active block. For any $r'>\max(b,\lambda_z)$ its $r$th power is bounded by $C(r')^r$ by the component expansion, with the exit included even at the last demand. Take $r'$ close enough to $\max(b,\lambda_z)$ that $r'z^{-\kappa}<\lambda_1(v)$. Undoing the discount on sparse paths leaves strict exponential separation. The marked statement concerns this deployment rule.

\end{proof}

\subsubsection{Supply levels that separate the two policies}
Use $g_b>.99$ and extra jump probability below $10^{-4}$, retaining $C_R,V(k_H)>.999$, $V(k_L)<.001$ and $R(0;t_b)>.998$. From \eqref{d:eq:b} one can take $.40<b_\cat<.42$ and $.49<b_\ex<.501$. Use the enclosing intervals $[l_i,D_i]$ in \eqref{d:eq:A}. For $u=1/2$, $q=.60$ the following are outward intervals, applicable separately to the two matrices.
Table~\ref{d:tab:enclose} shows how much the restriction to one slot can cost in both examples.
\begin{table}[htbp]
\caption{Outward enclosures at $u=1/2$ and $q=.60$, for either powered matrix.}\label{d:tab:enclose}
\centering
\begin{tabular}{@{}lccc@{}}
\hline
Plant&Critical $q_c$&One slot $\lambda_1$&Unlimited $C_v$\\
\hline
Catalytic lane & $(.652,.673)$ & $(.537,.562)$ & $[.595,.620]$\\
Exchange pair & $(.644,.661)$ & $(.638,.661)$ & $[.700,.726]$\\
\hline
\end{tabular}
\end{table}

The roots increase in $b,v$ by matrix comparison. With $t=b(1-q)+(1-u)b+uvq$ the quadratic gives $(t+\sqrt{t^2-4b^2(1-q)(1-u)})/2$. Substitution at the corners gives the table. The critical fraction increases in $v$ and decreases in $b$. Thus even at a production frequency $.10$ above the ordinary opportunity frequency, the probability of sustained service in \emph{both} full controllers is exponentially smaller than with unlimited provision.

For $u=q=.995$, requiring opportunity, funding, a locally correct matched return and new production in \emph{every} period from a full initial stock gives lower bounds on the factors of $.78211975$ and $.90092275$. These already exceed $.779$ and $.501$ from \eqref{d:I:eq:use}. This second comparison grants the incumbent policy all recorded information and even free renewal, while withholding the persistent write. At the lower supply in the table, no such conclusion for $\cat$ follows from the same bound. Both supply settings correspond to positive rates obtained by inverting the two exponential arrival probabilities.

At the higher supply the marked row maxima at $z=1/2$ are bounded by $\max(b,D_i-u q l_i/4)$, below $.625,.726$. Multiplying by $2^{1/8}<1.091$ still leaves strict gaps, so $\kappa=1/8$ works. Both sets of parameters satisfy Proposition~\ref{d:prop:cap}.

\subsubsection{Correlated timing, random loss and the same learned apparatus}
Consider a finite external process with joint transition probabilities $p_{i f a j}$ for next mode $j$, arrest $f\in\{0,1\}$ and potential production $a\in\{0,1\}$ after service. The mode need not be visible. These flags can be correlated within and between periods, but the potential schedule is independent of the instrument and its trial noise. The freshly loaded sign remains independent. Pressure comes only from actual service. Each attempted use still costs one. Define $w_0=b,w_1=v$ and the scalar external matrices
\[
 H(t)_{ij}=\sum_{f,a}p_{i f a j} w_f e^{t(a-f)},\qquad R=\rho(H(0)).
\]
Assume the driver is irreducible, with a way to fill to arbitrary finite levels by passive steps of positive probability. Require the initial instrument and driver to have access to their maximal product behaviour, for instance all four flag pairs on each driver edge with a positive driver self-loop. We specify below which steps require stronger support.

\begin{thm}[Supply criterion under a modulated drive]\label{loc:physics-costs-199}\label{d:rS28}\label{d:th:mod}
The greedy returned factor preserves $R$ in the supremum over finite stores exactly when
\begin{equation}\label{d:eq:mod}
 \frac{\ell\tr H'(0)h}{R}
 =\sum_{i,f,a,j}\frac{\ell_i p_{i f a j}w_f h_j}{R}(a-f)\ \ge0 ,
\end{equation}
where $\ell,h$ are positive left and right vectors of $H(0)$ with $\ell\tr h=1$. For a negative balance the exact factor is given by \eqref{d:eq:flow} on the scalar driver with the two plans in the proof. If, in addition, a surviving end stroke independently destroys the entire stored stock with probability $\delta>0$ after possible production, a strict gap from $R$ follows whenever an opportunity has positive probability in at least one mode. Uniform support gives the explicit bound below. The exact new factor is obtained from a family of finite reset polynomials.
\end{thm}

\begin{proof}\label{loc:physics-costs-208}
Condition on the external flag path. By the stock induction, the greedy policy still maximises the number of funded uses. Even a reset preserves the two inequalities, since it sets both stocks to zero and preserves the use counts. The backward argument with $bI,A$ is unchanged. For entry $\nu$ independent of the drive, conditional returned mass is $b^{r-N}\nu A^N\one$. Lemma~\ref{d:lem:order} bounds this between $c b^{r-N}v^N$ and $C(1+r)^{k-1}b^{r-N}v^N$, uniformly in the flags. For bounded small $N$ the lower bound follows from \eqref{d:eq:A}. Thus every factor calculation here is exactly scalar on the drive, even for reducible learned states. This reduction does not substitute a different learning algorithm. For correlated entries, split the finite support and use the appropriate powered root for each entry. In the unmetered problem, acting at every opportunity gives $H(0)$.

In the scalar problem, allow the controller to skip with weights $b$ and increments $a$, or to act whenever offered with weights $w_f$ and increments $a-f$. Giving a planner the drive mode but no future trials can only improve its choices. The greedy policy already maximises conditional success even if future flags are known, so this relaxation is exact. Empty stock can skip. Passive access gives the starting cushions for Theorem~\ref{d:th:balance}. In the unmetered comparison $\sum_j H(0)_{ij} h_j=R h_i$ and a skip gives strictly less whenever this row can offer a use. For any balanced flow subtract the log ratio of $h$ at successive states, which sums to zero.

Each row contributes to $H(x)-\log R$ in proportion to its weight, where $H(x)$ denotes the flow objective of \eqref{d:eq:flow}. The contribution per unit weight is the logarithm of the ratio of the priced row sum to $R$, minus the conditional relative entropy with respect to the normalised priced row. Both summands are nonpositive. Equality requires every row with an opportunity to use the plan that takes it and requires the conditional probabilities to be proportional to $p_{i f a j} w_f h_j/h_i$. At rows without offers the plans coincide. Irreducibility then gives exactly the invariant flow in \eqref{d:eq:mod}. A nonnegative balance makes that connected flow feasible. A negative one forces a strict gap by compactness, including after any pruning. Differentiating $H(t)h(t)=\rho(H(t))h(t)$ at zero and multiplying by $\ell\tr$ also identifies this as the logarithmic root derivative, since the positive root is simple.

For purging, use the probability law on flags
$\widetilde p_{i f a j}=p_{i f a j}w_f h_j/(Rh_i)$.
Let $m=\min_i\sum_{a,j}\widetilde p_{i1aj}$. When $m>0$, in each disjoint pair of periods the joint conditional probability of an independent purge after the first period and an opportunity in the second is at least $\delta m$. The instrument must then skip the second opportunity. Relative to the unmetered flag weight each such pair costs at least a factor $b/v<1$ on that event. All other misses multiply by at most one. The endpoint ratio $h_{\rm start}/h_{\rm end}$ is bounded. Iterating conditional expectations over pairs gives
\begin{equation}\label{d:eq:purgegap}
 \Lambda_\delta\le R\sqrt{1-\delta m(1-b/v)}<R
\end{equation}
uniformly in capital. For any irreducible finite drive with an opportunity in at least one mode, a longer fixed block suffices. Choose from each starting mode a positive-probability path with an opportunity at a time at least two, extending it to a common length arbitrarily. Require the purge just before that opportunity. Take the smallest of the path probabilities times $\delta$ and the reciprocal block length in place of $\delta m$ and $1/2$. This proves the gap even for periodic opportunities.

To calculate the factor with purges, let $G_{k,M}$ be the scalar $k$-step returned matrix on the driver starting empty under the greedy policy, with no purges and the final stock summed out. Define $G_{k,\infty}=G_{k,k}$ since at most one new unit arrives per period. Let $\Lambda_{\rm dry}$ denote the no-purge finite-cap supremum from \eqref{d:eq:flow}. Then
\begin{equation}\label{d:eq:purge}
 \Lambda_\delta=\max\left\{(1-\delta)\Lambda_{\rm dry},\
 \sup\left\{z^{-1}:z>0,\ \exists n,\ 
 \rho\left(\sum_{k=1}^n z^k\delta(1-\delta)^{k-1}G_{k,\infty}\right)>1\right\}\right\}.
\end{equation}
In this formula take $0<\delta<1$ and access to the relevant empty modes, as under full support. Otherwise restrict to actual access. From empty, larger caps weakly increase total funded uses pathwise. Indeed, the larger system dominates in $N$ and $N+h$ by the same induction with the larger ceiling in the minimum. Thus $G_{k,M}$ is entrywise increasing and stabilises at $M=k$. This supplies exactly the finite-polynomial step in Theorem~\ref{d:th:reset}, even though a helpful empty bypass does not obey single-word replay. The no-purge part has factor $(1-\delta)\Lambda_{\rm dry}$. The first purge at step $k$ contributes precisely the displayed coefficient. Apply the excursion proof and the two scalar bounds. At $\delta=1$ all periods after the first are passive from empty. At $\delta=0$ use \eqref{d:eq:mod}. Purging before production would change the coefficients.
\end{proof}

\noindent\textit{Equal mean production with different outcomes.}  In one drive mode take $u=.5$. Set the production probabilities $(q_1,q_0)$, conditional on an opportunity and on no opportunity respectively, to $(.98,.22)$, or exchange them. Both have mean $.60$ on the unselected flag process. Equation~\eqref{d:eq:mod} reduces to $b q_0\ge v(1-q_1)$. The first passes because $.22 b>.02v$, and the second fails because $.98 b<.78v$ for both stated plant ranges. Independent production with probability $.60$ also fails the test. For independent production with probability $q$, \eqref{d:eq:mod} reduces exactly to \eqref{d:eq:qc}. If production is allowed only on powered service, an empty slot can be absorbing. In particular, if powered use always produces a pellet, empty and full initial stocks can give different factors. One cannot infer access from the production statistics of already active cycles.

\section{What a change costs under alternative rules}\label{d:block:16}
A powered turn and a turn that immediately restores the expended unit are different events. We calculate their rates separately. We then enlarge the class of decision rules, retaining the same observations and charges, to determine when the protected controller has an advantage. Any strict comparison must identify a physical difference between the alternatives.

\subsection{Formation of an unprogrammed orienting contact}\label{d:sec:bearing}
Use the collar and drive of Section~\ref{d:G:sec:medium}. For this special case, take a reserve of $2C$, compulsory draw $3C$ and incident stroke $5C$ for nonterminal work at most $C$. They leave at least $3C$ before clipping to $2C$. Without the stroke the draw is impossible. The wet startup is paid separately. With $m$ sites, $m_b$ bonds, $L$ transport cells, $B$ passive storage slots and $n$ pulses, the shutters give an $O(n(1+m+m_b+L+B))$ bound on admitted material and incident work at fixed prices. Scaling the store requires bounded local access costs and holding losses that do not grow with size.

At a dry contact use impulse $P+Ts$ with $0<Y_c<P<T-Y_c$, $s=0,\pm1$. A blank signal preloads the positive face, and either signed signal delivers the indicated face. Raising the cross-face yield above $P+T$ after seating excludes later correction. The unknown mounting cancels by Lemma~\ref{d:G:lem:imprint}. Use the first-service and calibration masses conditional on faithful locking in \eqref{d:G:eq:cal}, the two values \eqref{d:G:eq:bv} and the inverted response $v_-$ from \eqref{d:G:eq:mix}. Let $G_0=\Pp(H_0)$ include the specified wet geometry, faithful locks and completion before initial service, as in \eqref{d:G:eq:mix}. Including inverted calibration and primer uncertainty, the joint one-slot product is
\[
 G_0\left\{c_+\nu_0\Tcal_1(v)^n\one+
           c_-\nu_0\Tcal_1(v_-)^n\one\right\},
 \qquad \nu_0=(1-\gamma_0,\gamma_0)
\]
by \eqref{d:eq:one}. Other geometries enter separately. Here a change requires the tested laminate to take over with the opposite compulsory face. The four entry powers $1,2,d+1,d+2$ and their physical requirements are those of Theorem~\ref{d:G:th:form}. The quantitative regime of Section~\ref{d:G:sec:medium} fixes the parameters without refitting. Theorem~\ref{d:G:th:joint} and Corollary~\ref{d:G:cor:wear} give the dilute-chain and first-break laws, including the $1/16$ frequency test.
With the scaled passive pockets, the contact follows the stock dynamics derived in Section~\ref{d:sec:fullprediction}, with $k=1$ and scalar $v$ as derived here. Its balance point is $d_* = .416784/.656784$. Thus $.60$ misses the threshold despite exceeding $.5$. If one changes only the recess clock to $q=d_*$, the predicted coefficient of $B^{-2}$ is $\pi^2d_*(1-d_*)/4$. The proof uses the actual paid values, with no free processor and no estimate of the threshold from long-run outcomes.

\subsection{Capacity and revision currents of the paid learner}\label{d:sec:fullprediction}
The powered operator $A$ here is the actual verified or operative matrix of Lemma~\ref{d:lem:finite}, with its fitted tables, role, guards and re-engagement law. It is not replaced in the physical process. The calculation uses its reachable root $v$ and the index $k$ that counts successive maximal blocks. This is possible because a passive period acts as $bI$ and the potential supply flags have the stated independence. The time limit includes every powered attempt required by the actual programs. The stock $B$ in this section is the number of pellet positions $M$ in \eqref{d:eq:T}.

\begin{thm}[Size, service and changes of the complete organisation]\label{loc:physics-costs-252}\label{d:rS29}\label{d:th:fullsize}
Under the independent inlet hypotheses of Theorem~\ref{d:th:ind}, $0<u,q<1$, let
\[
 R=(1-u)b+uv,\qquad d=\frac{uv}{R},\qquad \lambda_B=\rho(\Tcal_B(v)).
\]
The following sharp limits for the optimal return factor also apply to primary service for the operative choice of $A$.
\begin{align}
 q<d:\ &\quad\sup_B \lambda_B<R\quad\text{as evaluated in \eqref{d:eq:sup}},\nonumber\\
 q=d:\ &\quad\lim_B B^2\log(R/\lambda_B)=\pi^2 d(1-d)/4,\label{d:eq:fullcrit}\\
 q>d:\ &\quad\lim_B B^{-1}\log\log(R/\lambda_B)
       =-\log\frac{(1-d)q}{d(1-q)}.\label{d:eq:fullsurp}
\end{align}
The critical and surplus estimates, uniform in $n$, from Theorem~\ref{th:inherit} apply to the returned mass from full stock after division by $R^n(1+n)^{k-1}$. At the actual wet start, suppose that a single primer is available with fixed positive probability. After division by the polynomial factor, the same size formulas \eqref{eq:sizecrit} and \eqref{eq:sizesurp} at balance and in surplus apply to the paid family of sizes in~\eqref{eq:fabric}. At $q\ge d$ these statements about size also hold when demanding a fixed sufficiently small positive frequency of properly renewed changes, with actual reuse in order. Entry requires paid training on the coverage event. Account separately for the probability of this event and the cost of the hardware. These are size predictions for the installation family with the stated inlet. A device with space for only one pellet uses the finite formulas of Section~\ref{d:sec:scarcity}.
\end{thm}
\begin{proof}\label{loc:physics-costs-266}
Given the flags, let $N$ be the number of funded uses under greedy timing and $F$ the number of opportunities. The returned mass is $b^{n-N}\nu A^N\one$. With constants independent of $B,n$, the quantity $\nu A^N\one$ is bounded above and below by constant multiples of $(1+N)^{k-1}v^N$ by Lemma~\ref{d:lem:order} and the positive lower row bound. Divide by $R^n$. The ideal weighted opportunity process consists of independent Bernoulli variables $f$ of parameter $d$, independent of the late production variables $a$ of parameter $q$, by direct multiplication. Under this law the remaining penalty is
\begin{equation}\label{d:eq:miss}
       \E_{\rm ideal}\big[(b/v)^{F-N}\big]
\end{equation}
up to the polynomial just described. This is a soft shortage penalty with an exactly known price, even for a reducible powered matrix. On $F\ge dn/2$ and $F-N\le dn/4$ the two polynomials are comparable. The complementary weighted mass is exponentially small by a Bernoulli deviation bound or the factor $(b/v)^{dn/4}$. It can be subtracted from the uniform lower bound for sufficiently large $B$ and $n$, absorbing bounded $n$ in constants. For starts with reduced stock, we also give a lower bound at small ages that is uniform in large $B$.

A withdrawal before receipt has net use $Y=f-a$. For $q>d$ the positive root of $\E e^{tY}=1$ is the logarithm in \eqref{d:eq:fullsurp}. On the ideal path, crossing $B$ forces at least one miss even from full stock. The discrepancy bound at the first missed use, with loss $1-b/v$, and the surplus lower construction with no misses give exactly \eqref{d:eq:fullsurp} and its uniform version. At $q=d$, $Y$ has variance $2d(1-d)$. The no-miss lower bound has the coefficient in \eqref{d:eq:fullcrit}. For a matching upper bound, on \emph{any} subinterval,
\[
       \sum(f-a)\ \le\ B+\text{number of missed opportunities in that interval}.
\]
This follows by summing the actual balance with nonnegative spill. In a block of $\lfloor TB^2\rfloor$ steps, the normalised mass of paths on which ideal drawdown exceeds $(1+\epsilon)B$ is therefore at most $(b/v)^{\epsilon B}$. The other paths have upper probability tending to at most $s(T/(1+\epsilon)^2)$ for the scalar variance just computed, by the covariance argument in Section~\ref{sec:joint}. Iterate uniformly in the initial stock, take $T$ large and $\epsilon$ small. This proves the matching upper bound with arbitrary rate slack, without turning a missed opportunity into the death of an individual.

Starting with one unit, follow the ideal net walk until reaching $B$ or zero. All these withdrawals can be funded until the first hit. The probability of reaching $B$ first is at least $1/B$ at balance and bounded below by a positive constant for a fixed surplus. Indeed, the harmonic hitting probabilities from one equal $(1-\lambda)/(1-\lambda^B)$ for $\lambda=d(1-q)/((1-d)q)$, with the continuous limit at one. This follows by solving the two-neighbour recursion with values zero at stock zero and one at stock $B$, ignoring holds. Finite paths to the boundary from all states make the stopping time almost surely finite. Require also $n$ further ideal steps without misses from full after the hit.

Here we may extend the independent potential flags beyond the horizon. Even if the hit occurs after the tested horizon the event suffices for the first $n$ steps. Independence after the hit gives the lower bound. For the polynomial comparison it suffices to hit $\min(B,n+1)$, since $n+1$ pays for $n$ further steps. The extra factor is thus at worst $1/(n+1)$ at balance, negligible on the $n^{\gamma/(\gamma+2)}$ scale, and a constant in surplus. A fixed wet priming and commissioning probability only multiplies entry. The upper bound from full still applies. These estimates give the claimed mixture asymptotics by the proof of Theorem~\ref{th:mix}. Charging an extra exponential price for filling every position would change $\kappa$.

To check actual changes, restrict the lower bound to the no-miss paths, and mark on a powered turn a correct $A^+$ return with production $a=1$. Before any stock restrictions the weighted operator on such paths at mark price $0<z<1$ is
\[
    (1-u)bI+u[A-(1-z)q A^+] .
\]
Each maximal powered block has a positive marked edge by \eqref{d:eq:A}, since $1-l_i/2<l_i$. Its root strictly drops by the positive eigenvector comparison. Other blocks cannot increase. Thus the mass with fewer than $\epsilon n$ marks is at most $C(R-\delta)^n$ for some $\epsilon,\delta>0$, by multiplying by $z^{-\epsilon n}$ and absorbing polynomial factors. This is negligible in both size regimes. After a withdrawal from positive stock, a pellet produced later in the period always fits in the space left by the withdrawal. If the oldest is used first and overflow discards new arrivals, at most $B$ of the marked pellets can be unused at the end. On either concentration window $B=o(n)$. Reduce the requested frequency slightly.

To require a further challenge on the next call, impose production at the last step and another opening opportunity with the prescribed relative draw. In the no-miss comparison, requiring production at that step can only increase stock and retains at least a fixed fraction $q$ of the probability. Append any fixed number of further funded correct changes using \eqref{d:eq:A}. This keeps a positive probability on every such covered endpoint.

For primary service use the operative matrix. Exits from the operative set have remaining factor at most $b<R$. At fixed $B$ Theorem~\ref{d:th:ind} gives the same order. Uniformly at large $B$, the upper bound follows by convolving the upper returned estimate at duration $j-1$ with $b^{n-j}$ and summing a geometric series with ratio bounded away from one. The prefix domination argument in that theorem extends the bound to competing timing policies. The lower bound is the actual returned event. Each of the finitely many small sizes incurs a strict loss, so these sizes do not change the mixture asymptotics. This concludes the proof.
\end{proof}

\subsubsection{Two measurable currents on the same working organisation}\label{d:sec:twocurr}
The same history supports two counts. One credits a completed change. The other also requires a fresh receipt in that period. Neither count requires assigning a price to a declaration of readiness.

Apply Corollary~\ref{cor:twocurr} to a fixed closed irreducible powered block reached at its actual first access. The marks are supplied by $A^+$ in Lemma~\ref{d:lem:finite}. The block has $v>b$ and positive marked mass by \eqref{d:eq:A}. For a reducible union make this choice before evaluating the frequency. If the time to first access can be unbounded, the age calculation uses Theorem~\ref{d:th:joint}. In the notation of the corollary, $\omega$ is the powered marked frequency, $V_+$ its long-run variance and $d=uv/[(1-u)b+uv]$.

\noindent\textit{Finite implementation of the price test.}  At fixed explained fraction $0<x=\rho^2<1$, write $\beta_R$ for the Robin parameter denoted by $b$ in \eqref{d:eq:robin}. The boundary relation gives $\lambda^\prime(\beta_R)=2k^2/(k^2+\beta_R+\beta_R^2)$. The stationary equation is $\beta_R(x^{-1}-1)(k^2+\beta_R+\beta_R^2)=k^2$. These equations determine the price directly.

\noindent\textit{Why first access matters.}  An upper block with internal powered weight $.90$ and exit $.01$ can feed a lower block with internal weight $.80$. Take the same change fraction $.5$ in both, passive service probability $b=.40$ and $u=.5$. The unrestricted factors are $.65$ and $.60$. A history that can remain in the upper block until almost the last demand need not have the same rate as a history measured inside the lower block. The first-access convention excludes that prefix from the latter clock.

\noindent\textit{Independent physical prediction.} 
For the aligned bearing, the powered probability of correct service on the opposite face is $g s p h/2$ at every orientation, where $h$ here is the matched slip probability. The marked fraction is therefore $\omega=.415872/.833568$, with $V_+=\omega(1-\omega)$ since its conditional probability given each past is the same. Take $u=.5$ and $q=d$. The formula in Corollary~\ref{cor:twocurr} gives $\rho_a^2$ between $.13338$ and $.13339$. The two coefficients are approximately $.60579$ and $.57216$, respectively. To verify the first, $\beta_R=-k\cot k$ has derivative $\beta_R'=-\cot k+k\csc^2 k$. The stationary point solves $k=(\rho_a^{-2}-1)\beta_R\beta_R'$ and lies in $(1.6581063,1.6581065)$ by substitution with the exact input. The maximum is unique since the Rayleigh formula is an infimum of affine functions of $\beta_R$ and the subtracted quadratic is strictly convex.

The second coefficient requires no eigenvalue fit. For the other two systems, use the full powered transition frequencies, including false admissions in the operative test. The lower success bounds alone do not identify $V_+$. The two specifications of revision measure different events on the same system. The first constrains periods that spend stock even when no new packet arrives. The second counts a subset on which the net debit is exactly zero.

\subsubsection{Two interventions across three physically different organisations}\label{d:sec:crossnew}

Apply the coupled interruption bound of Corollary~\ref{d:G:cor:pred} at the last sign-dependent setting, denoting interruption by $\rho_0$. Under the conditional hypotheses, the repeated bound is the $n$th power of the single-period bound. Equality holds with a perfect paid signal before an uninterrupted detent choice, symmetric matching, a blind default, prior losses included in the terminal probabilities and $\delta=0$. The targets are the conservative funded one-call bounds in the covered $\cat,\ex$ tests and the aligned full-slot bearing service. The storage intervention uses $u=.5$ and varies only the independent production clock. Define $H=\lim_B B^2\log(R/\lambda_B)$ at $q=d$ and $a=-\lim_B B^{-1}\log\log(R/\lambda_B)$ at $q=.80$.
Table~\ref{d:tab:interrupt} bounds the chance of success when the sign is interrupted. Table~\ref{d:tab:cross} uses the same three mechanisms with a change to the supply process alone. The ordering by tolerance to interruption therefore need not agree with the ordering by required receipt probability.
\begin{table}[htbp]
\caption{Interruption of the informative setting. Minimum uninterrupted fractions are rounded down. The last column bounds success for $\rho_0=.5$.}\label{d:tab:interrupt}
\centering
\begin{tabular}{@{}lrrrrrr@{}}
\hline
Plant&$U_*$&$V_*$&$\delta$&$S_0$&Minimum&Half cut\\
\hline
C & .778 & .819 & .001 & .790 & $\ge .2682$ & .7995\\
X & .500 & .950 & .001 & .910 & $\ge .9088$ & .7260\\
Bearing & .500 & .960 & 0 & .656784 & $\ge .3408$ & .7300\\
\hline
\end{tabular}
\end{table}

\begin{table}[htbp]
\caption{Supply forecasts at $u=.5$. The critical coefficient $H$ uses $q=d$ and the surplus exponent $a$ uses $q=.80$.}\label{d:tab:cross}
\centering
\begin{tabular}{@{}lccc@{}}
\hline
Plant&$d$&$H$&$a$\\
\hline
C & $(.652,.673)$ & $(.543,.560)$ & $(.664,.759)$\\
X & $(.644,.661)$ & $(.552,.566)$ & $(.718,.794)$\\
Bearing & .63458 & .57216 & .83437\\
\hline
\end{tabular}
\end{table}

For the last two columns of Table~\ref{d:tab:cross}, substitute the independently bounded $v,b$ above or the exact bearing pair into $d=v/(b+v)$, then use $\pi^2d(1-d)/4$ and $\log(4(1-d)/d)$. Both decrease for these $d>1/2$. We round the intervals outwards and the bearing limits to five decimal places. These estimates use no observed relation between survival and size. Interrupting half the signals gives a probability bound for a single service. The storage coefficients predict long sequences, with the powered matrix in each case retaining all the actual learned states where present.
\subsubsection{Interpreting the quantitative prediction}
\noindent Choose the physical current before changing capacity. At a fixed demand interval, measure strokes, delivered work, return modes and actual changes on short, independently funded preparations. Include the costs of failed preparations in the cost of entry. A separate interrupted-route test distinguishes an actual change of bearer from a redundant setting change. Solve the finite equations \eqref{d:eq:shadow} and the Poisson equation in Section~\ref{sec:data}. This fixes both axes of the multiplier plot in Section~\ref{sec:robin} without using any long-history loss curve.

\noindent\textit{Comparison under fixed physical conditions.} 
For the aligned bearing we compare two targets. One fixes the frequency of correct turns at its usual value. The other fixes the frequency of correct turns accompanied by immediate production, whose usual value is lower. On this apparatus the two constraints are different events and neither is in general contained in the other. The unrestricted log factor is the same. Their leading losses at balance differ by approximately $.03364/B^2$ per demand. In particular, doubling a large capacity should reduce each leading loss by a factor of four, even though their coefficients differ.

\noindent\textit{Conditions that would contradict the prediction.} 
With the independently specified class, fixed marked service test and order of limits, a different limiting coefficient at the measured covariance would contradict the current formula in Section~\ref{sec:robin} or its mapping to that system. A single finite-size discrepancy does not test a limit. The finite matrix or ordered kernel is the exact prediction there. A changed holding loss, a second simultaneous critical resource, a drifting posterior, an uncharged bypass or a new signal path must be assessed independently. One cannot infer those changes from a poor fit and then count the fit as confirmation.
\subsection{Comparison with other adaptive organisations}\label{d:sec:comp}
\subsubsection{External objectives and a complete finite comparison}
Grant every admissible layout the same raw surfaces, reservoirs, work and space ceilings, holding hazards, physical preparation time, openings, prior and range of terminal actions. Grant the same opportunities to learn and to avoid learning. A rival may spend the saved verification work elsewhere. All physical histories, including incorrectly wired layouts and failed trials, retain their actual costs. Neither party reads a latent sign, unmeasured orientation or future random seed. Where appropriate, compare the devices twice. In one comparison the rival receives the actual paid report. In the other, both devices have access to the same underlying experiments. Equality of raw access does not imply equality of the resulting information.

Let $T$ mark an actual setting change appropriate for the new load and successful service, with the physical transfer required in $\cat$. Let $B$ mark that a new usable opening was actually supplied on that change. When comparing stores with other renewal mechanisms, use the common quantity of deliverable opening work at the outlet, testing it by an actual subsequent draw. Record the joint probability of service and $T$, and of renewed $T$ followed by a further successful response to another fresh reversal. One can score a future ability from any state by running the same ordinary policy and hidden load distribution for $k$ further steps and counting success on a specified challenge event, with or without a currently full slot.

For example $g=P_{TB}P_{TB}\one$ gives the probability of two consecutive newly supplied correct changes without new commissioning. Here $P_{TB}$ restricts actual service to the indicated physical marks. A stronger physical test can require actual use of the next pellet. Keep its serial position as a mark. A surviving but disabled state can have positive service probability and $g=0$. None of these scores requires a particular implementation. A rival without an AFM record can outperform the controller on all of them.

\begin{thm}[Exact comparison and the limits of strict preference]\label{loc:physics-costs-357}\label{d:rS31}\label{d:th:comparison}
For finite physical alphabets, slot schedules, memory bounds and fixed hardware budgets, all attainable vectors of finite-horizon service, transformation, future capability and expected expenditure are given by the following construction. For any specified pair, class, external price or common budget, it gives necessary and sufficient tests for strict preference, a tie or a loss. There can be no strict uniform preference over an admissible class containing an externally equivalent realisation.
\end{thm}
\begin{proof}\label{loc:physics-costs-360}
Enumerate the possible physical wirings and their finite memory-state and receipt-to-command transitions. Include initialisation, read, private draw and quench instructions. The finite schedules bound the number of command slots. Equivalently, for a finite menu of positive-duration commands, divide the hard deadline by the smallest command duration. Autonomous continuous races within a slot are integrated in its kernels. Test wiring, slot, stock, time, information and work guards at each access, including attempted illegal commands with their real failure behaviour. A conditional action may depend only on an accessible register. Use a single shared table entry for every occurrence of the same controller input. A specified mark sequence or finite counting rule is implemented by taking the product with a finite automaton used by the analyst, with no feedback to the controller. For each admitted wiring compute \eqref{d:eq:master} and \eqref{d:eq:charge}, replacing $\one$ by the required endpoint column as appropriate. For a terminal survival reward and price vector $c^\star\ge0$ the difference between designs $F,B$ at $r$ is strictly positive exactly when
\begin{equation}\label{d:eq:price}
 S_F(r)-S_B(r)>c^\star\cdot(C_F(r)-C_B(r)).
\end{equation}
Use the same test for any fixed linear combination of the external scores. Equality and reversal give ties and losses. Intersect these half spaces for the entire competitor list, or retain nondominated vectors at a hard expenditure cap. For strict preference in a vector comparison, require that no specified coordinate be worse and that at least one be strictly better. If each design is better on some coordinate, they are incomparable in this order. Actual structural priors enter through $\pi_\omega$ when forming from unchosen regions. Randomisation is included only through its realisable charged draws or installed lotteries.

With access to the full paid history, one can compute the best value by working backwards from the last receipt. At a public history $H$ let $\sigma$ be the unnormalised row of hidden physical masses. For an admissible command $a$ let $K_{a,o}$ be its charged kernel to receipt $o$, with failure either a terminal output or killed as appropriate. Let $r_a$ be the column of immediate external rewards less actual prices including deaths. If $g$ is the column of terminal rewards, conditioning on the next receipt gives the best value $V$ of a decision tree
\begin{equation}\label{d:eq:dp}
 V(H,\sigma)=\max_a\left\{\sigma r_a+\sum_o V(Hao,\sigma K_{a,o})\right\},
 \qquad V_{\rm end}=\sigma g .
\end{equation}
The updated row $\sigma K_{a,o}$ already carries the mass of branch $o$. By induction its optimal continuation contributes the corresponding term in the sum, without normalising on survival. These continuations can be chosen separately for distinguishable receipts. If the controller cannot store that history, enforce the table equalities above or use the recursion as an upper bound. Reversible actions, alternate experiments and post-receipt corrections enter as further branches whenever physically available. The choice being maximised over cannot depend on a hidden state. In particular one may compute for each price the shortfall of a proposed first action from the maximum. Summing these shortfalls down the \emph{actual} receipt tree telescopes to the loss from the optimal tree. This local criterion handles ties caused by unreachable histories.

Every physical finite device maps to one listed wiring by reading off its transitions. Every counted wiring has the specified admissible implementation since the enumeration starts with physically available layouts. Hence the procedure does not assume that a memory relaxation is attainable. For indefinitely repeated use of a fixed finite installation, the maximal accessible root and then the maximal chain length at that root give the exact exponential and polynomial comparison by Lemma~\ref{d:lem:order}. Equal orders do not establish equal finite-time probabilities. In the equal-order case use the full products or the occupation test of Section~\ref{d:sec:pop}. Entries of a computed matrix can involve real physical rates. These mathematical sign tests do not imply that equality is decidable for arbitrary real inputs.

Finally, two different wirings can be externally equivalent. Pair their initial states and suppose the joint law of next external receipts, resource charges, physical marks and paired successor classes agrees at every paired state. Induction gives equality on cylinder events and all the stated objectives. For example, swap two equivalent internal signal lanes or implement an identical paid transition table. Removing internal bookkeeping with no external consequence can even save resources. No strictly larger score for the named implementation is possible against all such competitors.
\end{proof}

\subsubsection{Observable conditions giving strict separations}

A strict advantage can arise when the competing device has less information at commitment or cannot reliably implement its chosen setting. We bound these two effects at the last decision before service.
\begin{prop}[A quantitative information and delivery bound]\label{loc:physics-costs-382}\label{d:rS32}\label{d:prop:info}
At the last irreversible binary choice, let $\mu_+,\mu_-$ denote the subprobability laws of the information available on live paths under the two equally likely loads. Use a common dominating measure and densities $m_+,m_-$. For an upper bound, include every remaining physical variable capable of selecting the delivered setting, even a passive one. Let
\[
 L=\tfrac12\int(m_++m_-),\qquad \Delta=\tfrac12\int |m_+-m_-|.
\]
For unequal live masses, $\Delta$ is half the $L^1$ distance. The largest absolute difference on a live event alone may be larger. A coupling of the \emph{complete} receipt laws, including a loss symbol, bounds $\Delta$ by its disagreement probability since restricting the $L^1$ integral to live outcomes can only decrease it.
With fresh terminal races, let correct and incorrect detents have service ceilings $H,J$ with $H\ge J$. With exceptional mass at most $\delta_s$ the best service is at most
\begin{equation}\label{d:eq:info}
 \delta_s+U L+(H-J)\Delta/2,\qquad U=(H+J)/2 .
\end{equation}
With the terminal probabilities exactly $H,J$, both actions immediately feasible and no exceptions, choosing the larger density attains the bound on this information set. Physical attainment additionally requires that the likelihood comparison be observable and implementable within the paid timing, memory and work limits of Proposition~\ref{d:prop:ceiling}. A hidden selector granted in the relaxation need not be available to the device. For state-dependent terminal effects, costs or future values replace the two integrands by the corresponding conditional reward columns in \eqref{d:eq:dp}.
\end{prop}
\begin{proof}\label{loc:physics-costs-394}
At a live receipt the two unnormalised payoffs are bounded by $(Hm_++Jm_-)/2$ and $(Jm_++Hm_-)/2$. Their maximum is $(H+J)(m_++m_-)/4+(H-J)|m_+-m_-|/4$. Integrate and grant exceptional paths full value. Overlap, aborted attempts and one-sided loss are included. Randomisation cannot exceed a pointwise maximum. The maximising choice also proves the stated sharpness. If the physical action keeps changing after the purported cut, move the cut or include the later dynamics in the payoff. A private score or self-aligning strain can carry the distinguishing information without an explicit decision bit.
\end{proof}

In $\cat$, allow a correct tip at no cost to obtain a bound on the detent alone. Use $(H,J)=(.819,.737)$ in $\cat$ and $(.95,.05)$ in $\ex$, with $\delta_s=.001$. Set $B_i=U_i+\delta_s$, giving $B_i=.779,.501$. Even with unrestricted information, the joint probability of service and retention of the old detent is at most $B_i$, by summing the fixed old-setting ceilings over both draws with each contributing probability at most one. A clutch locking it independently with probability $\rho$ gives $\delta_s+\rho U_i+(1-\rho)H_i$ by conditioning. At $\rho=.1$ the exchange bound is $.906$. A complete setting in $\cat$ includes the tip. With mandatory common passive costs and fresh symmetric terminal laws, its best input-independent average is at most $b$ by the explicit aligned average, coupling opposite loads with the same switch path and filling any missing branch with nonnegative potential service. In $\ex$ use opposite initial splits. This stronger bound of $b$ requires the restriction on the complete setting. It does not follow from a fixed detent when the tip can self-align.

For a fresh independent draw, a prediction based on past observations alone gives $\Delta=0$. For a signal subject to adaptive sensing, the total variation of the live submeasures cannot increase under a common receipt-processing kernel by the triangle inequality. If a sequence of exposures has uniform conditional variation bounds $\delta_j$ on as-yet identical histories including loss receipts, couple the next receipts by their common mass. Induction bounds the chance of a difference by $1-\prod_j(1-\delta_j)$ and hence bounds $\Delta$. Include all parallel backups, late measurements and reversals in those exposures. With shared simultaneous information, a rival receiving the very same diagnostic as the full controller has no disadvantage from this inequality. Redundancy creating a new physical channel can raise the bound, up to one.

For a concrete adaptive comparison, allow any stored predictor independent of the fresh draw, arbitrary processing of a single paid lottery bit at a chosen detent and one final write. In $\ex$ the bit has the two routing probabilities, subject to any common independent thinning. Its variation is at most $.90$. With no other varying cue the service ceiling is $.001+.5+.45(.90)=.906$. In $\cat$ give a \emph{repair} lottery bit whose probabilities, conditional on the common past, are $gR_5,gR_3$ in one order, with the same $0\le g\le1$ and no other distinguishing channel to the setting. The variation is at most $R_5-R_3<.085$. Even granting the correct tip gives $.001+.778+.041(.085)<.783$. Averaging over the common predictor preserves each upper bound by convexity. At $u=q=.999$ the funded lower bounds $u q l_i$ exceed these ceilings.

In $\cat$, a bit reporting the outcome of the whole service can also reveal tip alignment. Take a fixed tip and detent giving matched service above $.794$ and cold service at most $.001$ on the opposite load. The variation of this bit exceeds $.79$ even with timestamps and socket observations hidden. Consequently the $.783$ comparison requires isolation of the repair experiment. Apply \eqref{d:eq:info} to the actual live laws for a different assay.

Both devices have the same budget and may use arbitrary adaptive processing in the specified experiment. The comparison does not bound a rival that spends its budget on more observations. A cue that reveals the sign with probability $d$ and is otherwise blank has, in the absence of losses, $L=1,\Delta=d$ and attains \eqref{d:eq:info} at the stated exact symmetric terminal probabilities. A cheap accurate passive cue, an input predictable from paid memory, or a late reversible correction can thus eliminate the value of rehearsal.

The corresponding actual-change bound, including adaptive decisions on the old setting and the separate strict-match event, is \eqref{d:I:eq:use} and the calculation following it.

\subsubsection{Protection and the cost of retesting with equal information}\label{d:sec:seat}
In the comparison of Section~\ref{d:I:sec:joint}, two controllers can choose the same response yet leave the apparatus in different conditions for the next demand. Suppose that a fresh material retest occurs after commitment, with independent exposure loss $1-e^{-\gamma t}>0$, and its outcome never improves any later action, resource or physical state. A rival using the same paid report and action can omit the retest. Couple all other clocks. Every successful full path is available to the rival, with unused work retained or dissipated. If that exposure precedes indispensable exchange maintenance, the extra success mass on a common otherwise successful branch of mass $p>0$ is $p(1-e^{-\gamma t})$. If the loss only disables later deployment, the corresponding next-demand gain is this mass times the difference between active and disabled continuation when positive. In this stationary geometry a controller can issue the same commands without certifying the route internally. Awarding points for a certificate would conceal the advantage of omitting the retest under the external objective.

The added grip law reverses the comparison under the following conditions. This is a separate physical hypothesis, measurable with the controller disconnected. It lets us test whether the work needed for readmission can serve a second mechanical purpose. The grip responds to forces independently of which program produced them or whether its estimates were correct.

\noindent\textit{Dry contact hypothesis.}  The single power linkage for a moving detent has a sliding foot on a rough guide. Sliding to another setting releases the old static grip. The foot can bind again under normal compression during a fixed dry interval after a slide. A low-force isolated valve and the adjacent impulse port share this guide. A pulse of duration $t$ at normal stress $p$ above a yield $p_0$ enables binding at rate $\kappa(p-p_0)_+$. At fixed stress, counting unit impulses is equivalent. A passive closing stroke then shakes loose an unbound foot. It opens the active circuit permanently, without undoing completed service. Without sliding, a seated contact stays in place. The ordinary passive duty, fuel stroke and compulsory races are unchanged. The grip is insulated from the trial outcomes and has no readable state until closure. This is a second, post-actuation grip on the \emph{next} inlet. No current opening depends on the new grip.

There may also be lateral stress at the return guide. For example, two adjacent opposed control surfaces in equilibrium at the initial protected output have differential displacement $d(t)$ when one is driven out of balance. An independent break clock of rate $\tau |d(t)|$ is enabled while out of balance. A passive stop can retain the original displacement. Define $Z=\int(p-p_0)_+\dd t$ over the whole accessible loading interval, $D=\int |d(t)|\dd t$. With first binding irreversible during this interval, independence of the clocks conditional on the applied forces gives
\begin{equation}\label{d:eq:seat}
 s(Z,D)=(1-e^{-\kappa Z})e^{-\tau D}.
\end{equation}
Indeed, the probability of no binding solves $S'=-\kappa(p(t)-p_0)_+ S$ with initial value $S(0)=1$, where $p(t)$ is applied stress. The other contact survives with probability $e^{-\tau D}$, the exponential of the negative integrated hazard. The grip requires both binding and survival. We may set $\tau=0$ to isolate the effect of normal work. This law can be realised by a passive rough position and an opposed stop on the existing wall with the same positive-rate contact and yield primitives. Include any extra adsorptions and bonds in the layout probability. If they use the scarce species, add their actual number to the dilution exponent. In the fixed-trench example use the already required rough terminating contact. The clock rates and mechanical coupling are not consequences of information theory.

Each exposure on a private member requires a real opening and closing of the nearby test shutter. Assign a common unit of $Z$ to each full shutter pulse. Every use of that stroke consumes time and precursor and incurs a positive work charge $c_z$. The dry guide sees these strokes after setting the detent. A dummy press or a different device delivering the same stress counts equally. Allow additional transverse drives, multiple preparations, backups, passive locks and reversible commands if available. Count their \emph{total} contributions to grip and work, or use their actual independent paths to the inlet if a second linkage exists. The absence of validation alone does not classify a contact as defective.

The complete machine can accommodate this additional law. In $\ex$ place the foot after the changed endpoint is served on the control bus and before fresh route fitting and validation, with closure after final maintenance. In $\cat$ use the same geometry after the change, leaving time through post-service regrowth and route readmission. The current drive is latched throughout. Collect pulses from the installed-route test loads, including their preparation strokes, independently of whether a scored member survives. On each verified change at least $m$ such pulses occur by the fixed final validation batch. Choose that batch no smaller than any prescribed finite minimum before setting the counts.

Link normal loading to the physical shutter, even for an unscored load. Use fixed preloads and isolate the monitor's work and clock. The grip outcome is not exposed during a fitting, diagnostic or authorisation test. Include the same external closing forces on all controls. The energy for coupling and any added demand on the shutter can be prepaid by increasing the per-pulse charge, working capacities and training budget in Theorem~\ref{d:th:paid}. Recording the result supplies no energy to the grip.

For the lateral variant take the displacement from the actual output at a separately contacted stable address on the scheduled dry read, with reference position passively retained at commissioning. Disconnect the follower between readings. Switching a bank is atomic at that contact. The full stable-output calculation gives $D=0$ even though the base changes. A different circuit can hold that position by any means including a clamp. A device writing only the new base to a coupled old address can have $D>0$. For example, a displacement of two units for a time $t$ gives $D=2t$. This consequence requires a physically loaded second address. Without this loading, the calculation implies no survival benefit from preserving an otherwise unused output. In either version the covered powered lower bound for \emph{re-engagement} becomes
\[
 l'_i=l_i\min\{1,s(m,0)\}=l_i(1-e^{-\kappa m})
\]
by restricting to the original lower event and conditioning on its pulse path. The estimate for the original service through the current deadline is unchanged. For exact matrices split each actual marked word after the change by \eqref{d:eq:seat}, sending lost grip into supported disabled or failed states. Intact returns preserve the invariant of Lemma~\ref{d:lem:finite}. The additional loss must enter the enlarged state space before the original restoration estimate can be applied.

\begin{thm}[Same-report comparison over all histories]\label{loc:physics-costs-435}\label{d:rS33}\label{d:th:sep}
Keep the single compulsory grip, with failure leaving at most passive service $b$ per subsequent demand. Consider arbitrary sensing, memory, prediction, redundancy, reversal before the cut and resource strategies. Suppose that at every reached active start the conditional probability of preserving the power path on a serviced detent change is at most $\sigma$, averaged over that event. A zero-mass event imposes no condition. A sufficient bound from independent contact measurements is $Z\le z_0$ or $D\ge d_0$ on every such change, giving $\sigma=\max(1-e^{-\kappa z_0},e^{-\tau d_0})$ for the union. One may instead use either bound alone, or the actual conditional expectation of \eqref{d:eq:seat}. Put
\[
 R_B=B_i+(D_i-B_i)\sigma,\qquad L_F=u q l'_i .
\]
Here $0\le\sigma\le1$ and the passive bounds give $b<B_i\le R_B$. With one primed slot, the complete program strictly outperforms all these rivals in the exponential rate of primary service, renewed correct changes on a positive fraction of demands, and service with tested future capability if
\begin{equation}\label{d:eq:sep}
 L_F>R_B .
\end{equation}
For entrants with identical access and covered startup probability $p_A$ for the full program, a sufficient horizon for a strict advantage in primary service, even with perfect startup for the rival, is
\begin{equation}\label{d:eq:horizon}
 r>\frac{\log\{[1+(R_B-b)^{-1}]/p_A\}}{\log(L_F/R_B)}.
\end{equation}
Replace $p_A$ by the actual lower entry mass to give the competitor every assembly for free in the comparison. The full program also retains the single-demand correct-turn lower bound $u q l'_i/2$ for a funded turn from a full slot. This bound alone need not establish an advantage on a single change.
\end{thm}
\begin{proof}\label{loc:physics-costs-450}
Conditional on the actual past, let $a$ be the joint probability of service with the old detent and $t$ that of service with a new one. Then $a\le B_i$, $a+t\le D_i$. The mass returning with access to the linkage is at most $a+\sigma t\le R_B$. This upper bound grants unlimited future opportunities on surviving routes and even perfect current sign information. Storage choices cannot invalidate it. If an alternative can reopen a lost linkage, use its true surviving access probability or leave that alternative to Theorem~\ref{d:th:comparison}. From the first permanent loss,
\begin{equation}\label{d:eq:expbound}
 S_B(r)\le R_B^r+\sum_{j=1}^r R_B^{j-1}b^{r-j}
 \le [1+(R_B-b)^{-1}]R_B^r .
\end{equation}
This includes loss of the linkage after successful service on the last demand. The full working entry has a subevent of probability at least $p_A L_F^r$ by requiring opportunity, correct return, new supply and grip on every demand. This proves \eqref{d:eq:horizon}. With actual common startup mechanisms include their probabilities on both sides.

On that restricted event, a period without a correct change requires an unchanged input and has joint probability at most $1/2$. Weight a turn by $z\in(0,1)$ as in \eqref{d:G:eq:rare}. With $z=1/2$ and $\kappa_0=1/32$, $2^{\kappa_0}(1+z)/2<.77$. For $L_F>.77$ the mass of paths with few changes is exponentially smaller. More generally when $L_F>1/2$ choose $z$ small enough and then $\kappa_0>0$ small enough. This applies under \eqref{d:eq:sep} since $B_i>1/2$. Each new unit is used at the next step except possibly the last. For the future test append two actual changes, with conditional probability at least $(u q l'_i/2)^2$ from the full endpoints. The rival's joint probability is bounded by \eqref{d:eq:expbound} even before those extra requirements. This proves the claimed separation on external observations. The same proof works with a different lower factor whenever actual service with the stated marks and an appropriate endpoint has that lower exponential order.
\end{proof}

\noindent\textit{A common feasible regime.}  Take $u=q=.999$, $\kappa m\ge\log1000$, and compare with any rival using $\kappa Z\le.05$ on changes, or suffering $\tau D\ge\log20$ there. Then $\sigma\le.05$. The upper factors are $.78105$ and $.5235$. The full lower factors exceed $.787$ and $.907$ since $.999^3(.79)>.787$ and $.999^3(.91)>.907$. Both are strict. One can choose $m$ large enough to permit a positive number of cheaper strokes within the first bound. A responding rival using the identical report and command with no retest and no equivalent work has $\sigma=0$. Its long-run service probability is lower even if it can close freely on stays, use redundant sensors, calibrate at no cost, predict perfectly and renew by other means before loss. A controller that protects the second address with other circuitry and provides sufficient low-cost mechanical work remains an admissible competitor, but the estimate need not apply to it. The comparison requires no difference in cost or information at entry. With a continuously tunable $\kappa$ these inequalities hold on intervals. At sufficiently slow binding the advantage can disappear for the full controller too.

\noindent\textit{Work required to exceed the bound.}  With no lateral damage, write $C$ for a serviced change on a reached row. Concavity gives $\E[s(Z,0)\mid C]\le 1-\exp(-\kappa\E[Z\mid C])$ whenever the conditioning event has positive mass. To reach a factor $L\in(B_i,D_i)$ there must be rows with conditional mean normal work at least, or arbitrarily close to,
\begin{equation}\label{d:eq:workprice}
 \frac{c_z}{\kappa}\log\frac{D_i-B_i}{D_i-L}.
\end{equation}
Otherwise Theorem~\ref{d:th:sep} gives a uniform upper bound strictly below $L$. Here normal work counts at least $c_z$ per impulse unit. The condition concerns conditional means at some histories. The mean over unchosen patches can be much smaller. For a finite irreducible active law one can strengthen it to include frequency. Let the powered or full active block have stationary continuing flow $x^\star$ from \eqref{d:eq:tilt}, and mark every serviced change retaining grip by $Q$. For each retained word, distinguish the mass $p^0_e$ just before the grip draw from the retention probability $s_e$ on changed edges, keeping unchanged edges at their actual masses. Then
\begin{equation}\label{d:eq:seatentropy}
 \log\lambda=H_{p^0}(x^\star)
   +\sum_{Q=1}x^\star_e\{\log(1-e^{-\kappa Z_e})-\tau D_e\}.
\end{equation}
For deterministic pulses on the marked words this follows by substitution in the fixed-row identity proving \eqref{d:eq:tilt}. Include the finite pulse count in the word. With $\phi=\sum x^\star Q>0$, write $\bar Z,\bar D$ for the conditional flow means on changed edges. Since $H_{p^0}\le\log D_i$ by the row sum bound and $\log(1-e^{-\kappa z})$ is concave, necessarily
\[
 1-e^{-\kappa\bar Z}\ \ge\ e^{\tau\bar D}(\lambda/D_i)^{1/\phi}.
\]
With finite forces, the right-hand side must be strictly less than one. This joint cost, frequency and retention constraint uses the same successful paths as the supply test. It applies also to a competitor implementing the physical change by a different algorithm. For the cost of failed attempts use \eqref{d:eq:charge}.

\noindent\textit{Value of an additional stroke.}  Consider a common information set reached after the command has latched. Suppose that the only remaining effects of $n$ equal pulses are grip, an independent survival factor $e^{-h n}$, and a prepaid price $cn$. Let $B$ be the external continuation value with a lost linkage and $A\ge B\ge0$ that with an intact one, both including any still-unscored current service. They can be calculated from \eqref{d:eq:dp}, including the actual future funding law. Assume no observation of binding and write $G=(A-B)e^{-\tau D}$ for fixed lateral exposure. Then the exact common-scale payoff is
\begin{equation}\label{d:eq:local}
 W(n)=e^{-hn}[B+G(1-e^{-\kappa n})]-cn .
\end{equation}
Increasing the number of pulses from $n$ to $n+1$ is justified precisely when
\[
 G(1-e^{-h-\kappa})e^{-\kappa n}\ \ge\
 (B+G)(1-e^{-h})+ce^{hn},
\]
by subtracting \eqref{d:eq:local}. The left side decreases and the right side increases weakly, so the first failure, or the physical cap, gives an optimum and equality gives a tie. Comparing any two lengths uses their difference in \eqref{d:eq:local}. Unobserved random lengths cannot improve the maximum. If pulses provide informative marks with subsequent choices, replace the fixed continuation values by the observation sum of \eqref{d:eq:dp}. Validation can then add value through the decisions that depend on the observations.

Specifically, for a test producing $o$ with probabilities $p_o$ and conditional payoffs $V_{oa}$ for feasible later decisions $a$ on the same conserved resources, its information alone is worth
\[
 \sum_o p_o\max_a V_{oa}-\max_a\sum_o p_oV_{oa}\ge0 .
\]
The second term is the best blind continuation on these same post-test states. To value the test as a whole, compare the first term with the best continuation available without testing, accounting for changes in stock, exposure and cost. The displayed difference vanishes exactly when a common maximising action exists on every positive-mass outcome, by summing the nonnegative regrets of a best blind action. Thus a test whose only use is a release decision after all consequential choices have become irreversible has no information premium unless that decision affects a future physical outcome. The preceding contact example establishes the value of the work itself while leaving open whether the certificate conveys additional value.

\noindent\textit{When a simpler controller can do as well.} In the steady two-position geometry the installed vector determines the reference at the route. The next comparison uses new marks. With the same hardware a rival can keep the stable setting on a separate latch, use the same paid diagnostic and detent rule and cycle the shutter without fitting a new evidence record. Suppose that a dummy load supplies every required normal impulse with no extra exposure, expenditure or time. Assume also that lateral displacement stays zero and that no future receipt depends on the omitted record.

Couple the diagnostics, commands and terminal noises of the two devices. The rival can reproduce a scheduled pulse train and match the other controller transitions whenever the original re-engages. Give the rival the same passive option after loss of contact. Allow it to remain engaged when a purely statistical veto would have stopped the original. If the veto is observable, the rival can always choose passive continuation from then on. If the veto is hidden, it suffices that continuation from either possible contact be worth at least as much as continuation from the disabled state. For example, the aligned $bI$ bypass serves $r$ further demands with probability $b^r$. If the active rule guarantees next service with probability at least $b$ conditional on each surviving history, induction gives at least $b^r$ over the same $r$ demands, starting from either possible contact.

Condition on the coupled states at the first discrepancy. Until then the active paths agree. At the discrepancy the rival retains at least the disabled value. Induction gives weak dominance in service probability. Dominance is strict if an avoided loss of positive probability yields a strict continuation gain. The same argument applies to performance at a fixed allocated budget. Expected lifetime work can rise because the rival survives longer. Together with \eqref{d:eq:local}, this comparison shows why the physical effect of a retest may be reproducible without the information in its record.

\subsubsection{When the evidence itself saves the next service}\label{d:sec:fault}
Checking a response can also reveal a fault before the next demand. This gives a second reason to pay for evidence, even when pressure pulses do nothing to improve the grip. The unconditional comparison covers two demands and begins before the first diagnosis. The rival may change \emph{both} response strategies, including by refusing to move.

\noindent\textit{Independent physical assumptions.}  Use the original shutter and fresh-load law with one primed slot, without the grip modification of Section~\ref{d:sec:seat}. A hard commitment moving either the catalytic seat or its repair detent, or moving the exchange routing detent, shifts a common dry inlet seal. After irreversible delivery of the setting, a lateral impact can open a fissure with independent probability $\theta=1-e^{-\lambda t}$. The current drive is already isolated. In $\cat$ this occurs after its pressure service, before re-admission. In $\ex$ it occurs after the delivered AFM endpoint, before re-admission and with the current liquid charges isolated. If there is no displacement, an intact seal remains intact. A displacement away and back may carry the same risk. All action paths, including passive motion, share this inlet. The sealed split or terminal service lottery cannot be modified by the impact. A failure of current service is counted as usual.

A low-pressure test stroke transmits a completion receipt across the same sleeve. An intact sleeve transmits the receipt. At a fissure an independent shunt clock of rate $\lambda_p$ enabled for a diagnostic time $t_p'$ prevents receipt with probability $\zeta=1-e^{-\lambda_p t_p'}$. The pilot is isolated from pressure support. There is no healing by these pulses, and no new loss on the sound sleeve. The only other effects are the ordinary paid tests. A full opening before a new service instead drives a damaged sleeve beyond a vent yield. The reserve then falls below the compulsory draw before any corrective action is available.

The model assumes ordered yield thresholds and no other work path. The pilot force lies below the vent threshold, whereas full opening exceeds that threshold on a cracked sleeve. The bypass is isolated and retains its actual probability $b$. There is no privileged software alarm. Any device can probe by paid pilots or any other available means. If another route can repair, reseat or open without venting, its true transition must enter the comparison. The gap below is for a compulsory, irreparable sleeve over this interval.

Choose ordinary unperturbed admission and validation on the full program with at least $m$ installed-route receipts on a successful change. The pilot is the completion face on each such shutter, with its debit included when setting the counts. A missing required receipt triggers the existing paid rejection procedure. The controller adds no route record and the cooling pin remains open. The old protected endpoint was already delivered. Use padded clearance and the same irrevocable current action, with passive support on that obstruction. A shunt does not alter a score conditional on completion. Charged padding can continue unused preparations on the copies. All post-impact work is isolated from current service. The new information affects the decision to leave the apparatus armed for the next demand. The same tests and activation rule can use that information without a separate fault classifier.

For an arbitrary rival, let $\Delta_f$ bound the total variation between the information laws for an intact sleeve and a cracked sleeve. Include all information capable of determining the choice between opening and passive service after displacement and before the next irreversible opening. Include all possible signals from redundant sensors, free motion and surviving physical state. Impose the bound conditional on the pre-impact history and current terminal noises independent of the impact, with the next load still fresh and inaccessible on the dry inlet. A self-acting difference in the physical opening decision counts even with no explicit read. Measure these laws on potential histories, including interruptions, before selecting accepted outcomes. A common upper bound $\Delta_f\le 1-(1-\zeta)^j$ follows for arbitrary adaptive use of at most $j$ pilot contacts with no other distinguishing channel by coupling the no-shunt outcomes. Store access, old reports and predictions can be arbitrary. No restriction is needed on how the first actuator is chosen.

\begin{thm}[Value of the post-change evidence with no mechanical conditioning]\label{loc:physics-costs-514}\label{d:rS34}\label{d:th:pilot}
Use the terminal ceilings $H_i,J_i$ from the application of Proposition~\ref{d:prop:info} and $D_i$ from \eqref{d:eq:A}. For $\cat$ and $\ex$, respectively, let $b_{\rm max}=.42,.501$ be the passive upper bounds and $b_{\rm min}=.40,.49$ the corresponding lower bounds on aligned holds. Assume $u,q,\gamma_0\ge.999$, $\theta=.40$, $(1-\zeta)^m\le.001$ and the original high-accuracy operating choices. Starting with working material before acquisition, the complete program has a joint probability of service on both demands above $.562$ and $.772$ respectively. Even a perfectly initialised rival with $\Delta_f\le.03$ has upper bounds below $.543$ and $.730$ respectively. These include adaptive competitors with the same diagnostic report, the same time and material budgets, and any alternative renewals through the indicated inlet. The rival can choose a different first action or retest schedule.
\end{thm}
\begin{proof}\label{loc:physics-costs-517}
Grant a rival the next opportunity and opening work for free in its upper bound. After displacement, let $a_0,a_1$ be its conditional probabilities of attempting a powered opening on the next demand in the sound and damaged cases. Allow passive survival even when an interruption prevents opening. No active information about that next sign is available without the opening. The next success probability is at most
\begin{align*}
 &(1-\theta)[a_0 D_i+(1-a_0)b_{\rm max}]
             +\theta(1-a_1)b_{\rm max}\\
 &\hspace{12mm}\le\max\{(1-\theta)D_i,b_{\rm max}\}
                  +\theta b_{\rm max}\Delta_f
 \ \le\ V_d:=\max\{(1-\theta)D_i,b_{\rm max}\}+\theta D_i\Delta_f .
\end{align*}
Use $a_1\ge a_0-\Delta_f$ and maximise the resulting affine function of $a_0$. An exact observation-dependent version replaces this upper bound by the integral of the maximum of the passive and powered joint payoff densities, as in Proposition~\ref{d:prop:info}. The bound holds at the specified level of total discrimination even if the rival optimises its exposure strategy.

Split the first demand by the initial tip match in $\cat$, or by the initial detent match in $\ex$. Before a switch, each match has prior probability $1/2$. On the matching half of the draws, allow the maximum $H_i$ on the current demand and $D_i$ on the next. In the other half an unchanged complete setting gives at most $J_i^0=.001$ for the catalytic tip or $.05$ for routing. Any delivery of a new required setting through the sole path entails displacement. Before the independent terminal races, conditional on any chosen setting, the two options therefore give at most $J_i^0 D_i$ or $H_i V_d$ in joint mass per unit incoming probability. In $\cat$ this requires the old \emph{tip} as well as the old repair setting. In $\ex$ later pilot outcomes cannot affect the committed race. Settings are final before those races, so conditioning on successful terminal noise to choose between these options would be inadmissible. Count every path with an extra switch as a success in the upper bound. The total is at most
\begin{equation}\label{d:eq:faultupper}
 \tfrac12 H_iD_i+\tfrac12\max\{J_i^0D_i,H_i V_d\}+.001 .
\end{equation}
Substitution gives at most $.542294$ and $.729181$ respectively, with outward rounding. This argument also covers an installed wrong calibration and an initially unavailable instrument, which have no extra control port.

For a lower bound use $\widehat l_\cat=.794,\widehat l_\ex=.928$ from the strict subtractions in Theorem~\ref{d:th:paid}. On the half of draws with no reversal, require an intact matched path with no displacement on the first demand. This excludes a move away and back. Require ordinary success on both demands. When the first service follows a correct change, couple it to the entire potential unperturbed successful transaction with all $m$ receipts. With probability $1-\theta$ the next powered call is available as before. With probability $\theta$ the fault occurs, and a missing receipt on that potential path has probability at least $1-(1-\zeta)^m$. This calculation includes potential pilots after the first missing receipt would have stopped the actual test. Up to that first failure the two paths coincide.

Partition the missing-receipt paths by their first missing pilot. In each part, paid rejection and the mechanical cooldown leave a supported passive course with the detent and tip or split aligned to the last delivered action, which serves the next fresh demand with probability at least $b_{\rm min}$. Pilot clocks are independent of the potential good path. Current service is unaffected, including in $\ex$ because the command, debits and padding are fixed. Discard the undetected-fault paths for the lower bound. On all branches one may require first opening, first production and a second opportunity, even when unnecessarily restrictive. The resulting bound is
\begin{equation}\label{d:eq:faultlower}
 p_A\gamma_0 u^2q\,\frac{\widehat l_i}{2}
 \left[(2-\theta)\widehat l_i+\theta(1-(1-\zeta)^m)b_{\rm min}\right].
\end{equation}
Using $p_A>.995$ from Theorem~\ref{d:th:paid}, the bounds exceed $.5627$ and $.7728$, respectively. If a pilot fails to produce a receipt with probability $\zeta=.001$ on a damaged sleeve, $m\ge7000$ suffices since $.999^{7000}<e^{-7}<.001$. The large batch is chosen before funding. The class with at most 30 identical pilots has $\Delta_f\le.03$ by the union bound. Passive information, more informative pilots and additional contacts enter by the same measured $\Delta_f$. No arbitrary cap on the rival is needed for \eqref{d:eq:faultupper}. Larger discrimination can erase the separation.
\end{proof}

Here the advantage comes from observing the physical outcome of a test. A rival that duplicates even the stress history but ignores all fault information has $a_0=a_1$ and the same upper bound with zero decision difference. A rival with a cheap reliable pilot can obtain the same information. The example establishes the value of the specified completion and veto rules, leaving open whether cheaper fault detectors exist. In the intact ordinary continuation all calibrated estimates still have their original law. Damage has its own new mode. A coupon calibrated for re-engagement with an intact sleeve is invalid in that mode. Undetected damage must be represented in the primary law and cannot be merged into the sound operative block of Lemma~\ref{d:lem:finite}.

The joint probability of damage and admission via a complete pilot sequence is at most $\theta(1-\zeta)^m$. One can choose the finite batch size in advance to bring this bound below any prescribed positive share of the error budget. In repeated applications the physical lifetime accounting applies to that additional first error on the intact history. The exact two-step result does not require the damaged rows to satisfy the original uniform powered lower bound. Theorem~\ref{d:th:joint} uses the augmented physical graph for this variant. Its explicit positive long-duration example uses the separate dry grip law.

\section{From formation to repeated change}\label{d:block:17}
A high conditional survival rate can coexist with a very small probability of starting. To compare the two probabilities, we follow entry and subsequent changes along the same history. In particular, Theorem~\ref{d:I:th:main} starts with an unselected region before assembly. The last calculation weights the possible sizes by both their cost at entry and their survival through the observation period.

\subsection{Formation and persistence of the bearing}\label{d:G:sec:joint}

A common design can dominate short records because it forms easily. A rarer design may dominate long records because it survives more often once formed. We locate the crossover to within a bounded number of periods, keeping the input law and the definition of service fixed.

\begin{thm}[Formation cost and persistence on one lineage]\label{loc:core-occupancy-8}\label{d:rG12}\label{d:G:th:joint}
Use the bounded mechanical medium with one slot, $0<u,q<1$, $0<b<v<1$ and reliable hard propagation on the correctly imprinted paths. Take a possible collar consisting of a chain of $d$ links with the separate compression recess. Allow arbitrary embedding of the chain, blocked geometries and extra nonconducting sites. Require a positive probability of an unblocked geometry. Use common motion and clock factors as in \eqref{d:G:eq:bv}, including the direct preparation law even on the aperture-only geometry. All rates and durations are fixed as $x$ and $r$ vary. Constants below can be chosen uniformly on compact sets with positive slack, including a common lower bound on the probability of the exposed chain and recess and a common bound on the number of sites. The declared passive retention barriers hold throughout. Independent patches receive no help from each other.

Let $P_r(x)$ be the probability in one unchosen patch of initial service and $r$ consecutive further services under the autonomous clamp. Let $J_r$ count the later periods with a live protected exposure, a correct change of the active face, compulsory service and production of a replacement pellet by that successor. The exposed part must actually take over. Let $\lambda=\Lambda_1$ from \eqref{d:G:eq:two}, so $b<\lambda<1$. There are constants $c,C,\kappa>0$ and $r_0<\infty$ independent of $x$ and $r$ such that for $0<x\le x_0$ and $r\ge r_0$,
\begin{align}
 c\{x b^r+x^{d+2}\lambda^r\}
 &\le P_r(x)\le C\{x b^r+x^{d+2}\lambda^r\},                        \label{d:G:eq:mixlaw}\\
 c x^{d+2}\lambda^r
 &\le \Pp(\text{initial service},F_r,J_r\ge\kappa r)
       \le C x^{d+2}\lambda^r.                                        \label{d:G:eq:joint}
\end{align}
The upper bound in \eqref{d:G:eq:mixlaw} holds even for the best allowed history-dependent policy in each geometry. For a policy that never makes causal use of the protected interaction, the primary outcome has upper bound $C x b^r$. Direct operation in the same ensemble gives a lower bound of the same order. Thus the separation in orders holds without selecting a correctly calibrated individual after the fact.

For $n$ independent patches, the joint event in \eqref{d:G:eq:joint} appears with probability tending to zero or one as $nx^{d+2}\lambda^r$ tends to zero or infinity. For service alone, replace the product by $n(x b^r+x^{d+2}\lambda^r)$. The two contributions become comparable within a bounded number of periods of
\begin{equation}
 r_\times=\frac{(d+1)\log(1/x)}{\log(\lambda/b)}\quad (x\downarrow0).
                                                                         \label{d:G:eq:cross}
\end{equation}
These are statements about the dominant contribution to a probability. The functional definition of service and the identity of each patch remain fixed.
\end{thm}

\begin{proof}\label{loc:core-occupancy-29}
\emph{Necessity and paid construction.}
The aperture must be occupied, giving an $O(x)$ entry bound. By the physical influence cut, the absence of a connected terminal path limits each subsequent period to the blind value $b$. An unready aperture can do worse. With a transmitting path but no compression site, at most one powered exposure is possible. Granting it a factor of one in place of $b$ increases the bound by at most $1/b$, regardless of when the trial is selected. Indeed, with $r$ periods and $k$ initial nonrenewable pellets the bound is $b^{\max(r-k,0)}$. A blind step contributes at most $b$ and leaves at most $k$ pellets. A powered step contributes at most one and leaves at most $k-1$. Either choice gives the bound by induction from $r=0$.

The decision to use a pellet can be made after a sign-independent opportunity flag. With both path and compression, the minimum site requirement is $d+2$. Even knowledge of the fixed calibration cannot raise the response above the bound in \eqref{d:G:eq:bv}, and the dynamically attainable optimum is bounded by the full-slot value of $K^r\one$. Since $K$ is positive, a positive right eigenvector $w$ gives
\[
  \lambda^r w/\max w\ \le K^r\one\le\lambda^r w/\min w .
\]
This proves the upper bound. Without causal use of the interaction, every geometry has at most the blind factor, even if a trial is physically initiated.

\emph{Sufficiency on the same lineage.}
The configuration with only the aperture, a successful initial stroke and no powered stop has probability at least a constant times $x$ and direct continuation $b^r$. The fully connected, initially aligned geometry with retained first pellet has probability at least a constant times $x^{d+2}$ including $c_+$, initial power and storage. The calculation of \eqref{d:G:eq:mix} gives its actual paid continuation. These disjoint events yield the lower bound for $P_r(x)$. It remains to show that the long runs of the latter type include repeated genuine changes.

\emph{Frequency of renewed transformations.}
Use the working aligned path. Retain the current orientation in the state for counting. From a full slot, the joint probability of capture, readout, correct seating of the opposite face, service and production of a pellet is
\[
 m_*=\tfrac12 ugsp h q>0 .
\]
The slot is full again at the end of this sequence. The two orientations have identical projected stock rows because effective signs are fresh and the blind preload has the same average value for either old face. Assign weight $z\in(0,1)$ for each counted event. The weighted row sums into the two stocks are exactly the rows of
\[
 K_z=K-(1-z)m_*\,e_1 e_1^{\mathsf T} ,
\]
where $e_1$ denotes the full-slot coordinate. This follows by subtraction on the actual successful edge. The reward requires no independent draw. The matrix remains positive and $\lambda_z=\rho(K_z)<\lambda$. For example, multiply $K_z w\le\lambda w$, which is strict in the full coordinate, by the positive left Perron vector. Thus
\[
 \Pp(F_r,J_r\le\kappa r\mid\text{aligned full start})
 \le z^{-\kappa r}(K_z^r\one)_{\rm full}
 \le C_z(\lambda_z z^{-\kappa})^r.
\]
Take $z=1/2$ and $0<\kappa<\min\{1,\log(\lambda/\lambda_z)/\log 2\}$. This is exponentially smaller than the full lower bound, giving the lower estimate in \eqref{d:G:eq:joint}. Even one such event requires the extra sites, which proves the upper estimate. The entry factor appears only once in the product.

\emph{Aggregation.}
For a one-patch probability $p$, $1-e^{-np}\le 1-(1-p)^n\le\min(1,np)$. Apply this to each event. Dividing the two contributions in \eqref{d:G:eq:mixlaw} gives $x^{d+1}(\lambda/b)^r$ up to constants. Taking logarithms proves \eqref{d:G:eq:cross}.
\end{proof}

\noindent\textit{Numerical frequency check.} 
At the declared values, $m_*=\tfrac12 ugsp h q$. The larger eigenvalues of the full and half-weighted matrices lie respectively in $(.6060,.6061)$ and $(.5586,.5587)$ by substitution into their quadratic polynomials. Since $2(.5587)^{16}<(.6060)^{16}$, one may take $\kappa=1/16$ in \eqref{d:G:eq:joint}. This gives a conservative positive lower bound on frequency for the indicated subset of long successful runs from aligned, full starts. The unconditional mass of those runs still decays with duration.

\begin{cor}[Permanent loss of the calibration path]\label{loc:core-occupancy-66}\label{d:rG13}\label{d:G:cor:wear}
In the family of Theorem~\ref{d:G:th:joint}, allow independent permanent contact failure after each successful dry service with probability $1-\chi$, $0<\chi<1$. Failure disables both future signal and discharge, leaving the direct mechanical route intact. No replacement bridge is supplied. The dominant factor from an initially aligned working chain is $\max\{\chi\lambda,b\}$. If $\chi\lambda>b$, both \eqref{d:G:eq:mixlaw} and \eqref{d:G:eq:joint} hold with $\lambda$ replaced by $\chi\lambda$ and the crossover changes accordingly. Below that threshold the full ensemble's primary service probability has order $x b^r$. At equality it has order $x b^r+x^{d+2}r b^r$.
\end{cor}
\begin{proof}\label{loc:core-occupancy-69}
For a full, aligned start, sum over the time of permanent loss. With $f_t=(K^t\one)_{\rm full}$ the exact probability is
\[
 \chi^r f_r+(1-\chi)\sum_{t=1}^r\chi^{t-1} f_t b^{r-t}.
\]
The term $t=r$ accounts for failure after the last requested service. Since $f_t$ lies between positive constants times $\lambda^t$, summing the geometric series gives the three cases. This upper estimate holds up to constant factors even with perfect knowledge of calibration, since all policies are blind after contact loss. The other geometries have the same direct or single-use estimates as before. For the lower count bound when $\chi\lambda>b$, retain just the paths of \eqref{d:G:eq:joint} with no contact loss, multiplying their actual mass by $\chi^r$. The upper bound on the count follows from the need for extra sites and the service bound for a working geometry. This proves the claims. A failure that vents the seal would give a different kernel.
\end{proof}
The strict operating advantage thus persists over a range of positive degradation rates. For the example the retention threshold $b/\lambda$ is approximately $.792$. The individual can keep meeting loads after losing this adaptive route.

\noindent\textit{Interpretation and failure tests.} 
Local accessibility rules out hidden alternatives that could provide the same function. The actuator construction identifies the sites required and the cost of operating the physical successor, allowing a comparison over repeated periods. Equation~\eqref{d:G:eq:joint} shows that the longer histories can include a linear number of real, funded changes. Only successes with an actual change contribute to that count. Removing the compression site or setting $q=0$ gives no repeated powered advantage at the exponential scale. Setting $v=b$ also eliminates the crossover. At the numerical design $\lambda/b$ is approximately $1.263$ and $r_\times$ is about $4.29(d+1)\log(1/x)$. Increasing the opportunity rate alone cannot guarantee this result when the cartridge producer is lost.

The chain restriction makes the exact common factor $\lambda$ transparent. For a finite catalogue of independently deposited geometries with the same direct law, each having a persistent operative subclass of entry mass comparable to $x^{k_j}$ and matching upper and lower bounds with continued service factor $\lambda_j^r$, the same disjoint summation gives $\sum_j x^{k_j}\lambda_j^r$ up to constant factors. Such a factor follows, for instance, from a positive finite service kernel with bounded eigenvector ratios and actual entry into its working states. It cannot be assumed for reducible transient chains with polynomial prefactors. If additional paths shorten travel or enable coherent parallel measurements, their own physical ceilings and costs must be used. Other deposition or transport laws may give different numerical exponents.

\subsection{Emergence from the same feed}\label{d:I:sec:counts}

\subsubsection{Access before deposition}

For the duration calculation, use the following simple geometry within Section~\ref{d:I:sec:medium}. The two working positions are on opposite lips of an insulating collar on their \emph{control} faces. An isolated narrow trench around the insulator has $d$ links, $d\ge2$, between them and $d-1$ internal rough contact positions. Their material faces can still touch along the original lane. The channel for conveying a word ends in a mechanical support and has no access to the release face. In $\ex$ use a seat at each end. Allow passive blocked geometries and sealed unused space. With a fixed positive probability the trench and a separate one-position side recess at the compression end are exposed. A shortest path of this length and a distinct recess suffice. Take the two-position single trench for exact orders. A fixed finite number of longer alternatives and inactive grains do not change the site powers at fixed duration if every path has at least $d$ links and requires the two endpoints.

Before loading, give the two positions deposition intensity $x$ and the remaining contact sites intensity $y$ with the same adhesion rule, independently given geometry. In particular $y=x$ uses a single dilution. The processor volume receives the independent local material of Section~\ref{d:I:sub:stack}. This is a separate raw species supply. No device is inserted there. The rates of this supply can be varied separately. A uniform dilution of \emph{all} necessary species would generally give other powers.

The following contact rules suffice for the port assumptions. Only an adhering grain transmits normal compression to the next cell. The stress decays to zero across a gap. On adjoining rough faces the wet binding clock makes a rigid link with probability $1-e^{-\lambda_b t_b'}$. A latched face advances through its travel on a transmitted impulse above yield. Attenuations in $[a_0,1]$ with $a_0>0$ permit propagation in $d$ ticks if the inlet impulse exceeds the maximal yield divided by $a_0^d$, including work of each intervening latch in the inlet budget. A returning drive unloads the contacts.

This is a mechanical power connection with no sign code. A disconnected terminal grain transmits no drive. Give every enabled grain the same laws. A rough contact can hold a mobile precursor against the wash. An untrapped precursor drains away before the piston moves. In the recess an opposed body provides the second surface on which the compression stroke can work. At each end aperture only the current operating support can transmit that stroke. The arresting face and the recess have the transverse capture clocks and separate shutters in Section~\ref{d:sub:bypass}. Dry precursor has insufficient work to open the inlet until compressed. A bypass discharges no pellet. The initial wet fill occupies a single central pocket that the operating test slots cannot replenish. Thus the compression site is necessary for two separate dry deployments even with unlimited arithmetic.

Shield the raw surfaces also from the clock drive. Electrode power cannot drive a load directly. The inactive tangential field is below every yield. During the preliminary pulses the externally driven field of the protected program is present on every position, with the controller isolated. During dry operation only a powered opening can couple the active field, expose the tests or move the terminal setting. No earlier partial line, test shell, discarded candidate, two-sided exterior mounting or inaccessible occupancy can act as a parallel terminal path. Such paths would require a change of geometry. Limit every wiring to the same physical time windows, single final outlet and compulsory races. Only the installed second detent can change at the output. At the real load, $x_1=0$. Derivative probes are confined to the copies. The integrated program uses only these ports.

These laws specify deposition independently of the scoring criterion. They permit a dry lane without active control, a connected trench facing an inert cavity, an oscillator, wired programs with no validation, and circuits that implement the correct logic but learn an incorrect response. The event that the control area realises the algorithm of Section~\ref{d:sec:learning} can be specified from the dry layout by the compilation of Lemma~\ref{d:lem:assemble}, before exposing the first hidden input. Let $\mathcal L$ be that physical layout event. Use one specified construction or a disjoint union of implementations. Let $\pi_{\rm hw}$ denote its probability. On the lower event take the particular production layout used in \eqref{d:eq:layout}. Every joint estimate counts this probability in addition to the conditional chance of operation.

\subsubsection{Four costs and a powered history}

Use a fixed finite set of common startup windows. In $\cat$ define the following events, increasing the number of pulses beforehand if needed.
\begin{description}
\item[$B$] Actual current, a paid direct same-type reconstruction with uninterrupted pressure, next current and renewed projecting end.
\item[$S$] Such a history with a simultaneously supported protected spare at a distinct position. The material-only event can also require the two assessed passive changes of \eqref{d:vtag:57} before commissioning.
\item[$I$] A full layout, successful acquisition, and a first powered turn in which the tested change performs its new function, followed by service and restoration except for new production in the extra pocket.
\item[$R_m$] A history with $m\ge2$ successive powered turns of this kind and compression after each, using the newly formed pellet after the first turn. Require the previous physical reconstruction and spare on the same lane.
\end{description}
For $\ex$ the entry event is establishment of the two covered seats and a paid founding service. Use their joint operation and new test-pair formation in place of the first two material events. $I,R_m$ concern functional turns of this same pair. We will also use events dropping the layout or coverage requirement. They are never substituted for $I,R_m$ in a lower bound.

Use the bounded two-position trench just specified, with the work restrictions of Section~\ref{d:sec:boundary}, independent processor feed and the inlet of Section~\ref{d:sec:scarcity}. Geometry, types and all operating laws after deposition are independent of $x,y$. The original intensity pulses end before operation. The controller cannot exploit arrivals washed away in the past. Let $a_\cat=1,a_\ex=2$ and $s_0=x^2 y^d$. Use $l=l_i$ in the original realisation and $l=l'_i$ in the added grip example. For a strict comparison take $l>b$.
Use $s=s_0$ in this entry calculation. Charge the actual binding law in the grip variant. Table~\ref{d:tab:contactorder} shows where the two systems first differ. One occupied position can support the first catalytic service, whereas exchange needs two. Both systems need an additional contact to renew the means of testing a change.

\begin{table}[htbp]
\caption{Orders of the one-region probabilities at fixed observation time. The first event includes the stated reconstruction in the catalytic system.}\label{d:tab:contactorder}
\centering
\begin{tabular}{@{}p{.39\linewidth}cc@{}}
\hline
History & Catalytic wall & Exchange pair\\
\hline
Founding service & $x$ & $x^2$\\
Two operative positions and preparation & $x^2$ & $x^2$\\
$I$ & $\pi_{\rm hw}x^2 y^{d-1}$ & $\pi_{\rm hw}x^2 y^{d-1}$\\
$R_m$ & $\pi_{\rm hw}x^2 y^d$ & $\pi_{\rm hw}x^2 y^d$\\
\hline
\end{tabular}
\end{table}
\begin{thm}[Formation with apparatus and learning]\label{loc:core-occupancy-127}\label{d:rI9}\label{d:I:th:forms}
For the fixed positive window, rate and charge margins specified above, with $0<x\le x_0$, $0<y\le y_0$, the one-region probabilities have the orders in Table~\ref{d:tab:contactorder} for each fixed $m$. Renewal requires one more contact than the first installed turn.

For $R_m$, the event of $m$ renewed changes specified above, let $\pi_{\rm hw}$ be the probability of the required control hardware, $\gamma_0$ the primer probability and $p_A$ the probability of covered commissioning conditional on the specified working entry. Use the actual conditional primer probability at that entry. With the original return bound $l_i$, there are constants $c_*,C_*>0$ independent of $x,y$ such that
\begin{equation}\label{d:I:eq:form}
 c_*\,\pi_{\rm hw} x^2 y^d\gamma_0 p_A (u q l_i/2)^m
 \le \PP(R_m)\le C_*\,\pi_{\rm hw} x^2 y^d .
\end{equation}
The same lower bound applies for any $m$ at fixed accuracy using local success events, with the clocks repeated after each service. The finite simultaneous confidence statement with deterministic allocation is used only through the specified $r_0$. With the resource scaling below the bounds for fixed $m$ are uniform in $L$, $2^L\asymp n$. For $n$ independent regions and any one-region order $p$ in the table the probability of at least one such history lies between $1-e^{-c n p}$ and $\min(1,C n p)$, for some positive constants $c,C$.
In particular, for a functioning first-layer event with the copying errors of Lemma~\ref{d:lem:assemble}, let $l$ denote the applicable lower return bound. For each finite $m\ge2$, a lower bound on $\PP(R_m)$ is
\begin{equation}\label{d:eq:formation}
 c_*\,x^2 y^d\,\frac{p_0^{D_0}}{2}\,\gamma_0 p_A (u q l/2)^m .
\end{equation}
The constant can be chosen independently of $x,y,m$ under the indicated fixed growth margins.
\end{thm}

\begin{proof}\label{loc:core-occupancy-143}
\emph{Necessity for any circuit.} Current needs one occupied conducting position. The loose line cannot react. A direct displacement at the sole clamp gives no precommitment test of the product. A protected spare requires two rough positions to be available simultaneously. The two members in $\ex$ also require two funded seats. An operating powered response requires the two endpoints and the $d-1$ internal rough faces by the stress law. After one opening the wet primer is exhausted. A second requires the separate capture contact. The conditional independence and upper adhesion bound, summed over the bounded number of site subsets, prove the stated powers even if every suitably connected program were perfect. Independence of the control cavity gives the extra factor $\pi_{\rm hw}$ for the named layout event. A more capable program cannot compensate for a missing physical path. For untyped responses omit that extra factor.

\emph{Starting materials.} Choose one admissible geometry before examining depositions. Require the indicated rough sites and no others. Use the lower adhesion bounds of Section~\ref{d:I:sec:medium} for occupied sites and fixed positive lower bounds for empty sites. A suitable chain of bonds costs at most a fixed further factor in the lower bound. For example, require each of $d$ wet locks at probability at least $1-e^{-\lambda_b t_b'}$. The precursor and work intake are exposed to every site, including failed ones. The selected \emph{event} has no effect on the input law.

At the wall, let initiation rates lie in $[\lambda_-,\lambda_+]$ during the unit seeding window. The probability of one wall initiation and none behind it is at least $(1-e^{-\lambda_-})e^{-m_0\lambda_+}$. A tip matching the first input costs a factor $1/2$. For the copy,
\begin{equation}\label{d:I:eq:body}
 p_{\rm body}\ge(1+e^{j_0}/L)^{-(L-1)}\ge e^{-e^{j_0}},\qquad
 p_{\rm exact}\ge p_{\rm body}(1-\rho_+),\quad
 p_{\rm variant}\ge p_{\rm body}\rho_- .
\end{equation}
The inequalities follow by multiplication of the odds bounds and $\log(1+t)\le t$. They sum over all initial bodies. Waiting times of total mean at most $(L+2)/\lambda_-$ give completion probability at least $1-1/M_g$ by time $M_g(L+2)/\lambda_-$, with $M_g>1$. The common attempt rate separates the choice of colour from the waiting time. Among at most $m_0+1$ possible captures a specified one wins by $t_g>0$ with probability at least
\[
 c_{\rm cap}=\lambda_-(1-e^{-\lambda_- t_g})/((m_0+1)\lambda_+).
\]
Use fresh two-link formation on the seated support with probability at least $c_s>0$, from the two-jump version of the same estimate, and a wash retaining the clamped wall with probability at least $c_w>0$. In particular one may take
$p_d=(1-1/M_g)e^{-e^{j_0}}\rho_- c_{\rm cap}c_s c_w$
as a conservative build bound for Section~\ref{d:sec:learning}, counting the indicated extra link check only once in the schedule. Loss of the wall enters the corresponding loss group and precludes a retry. One may expose potential builds before the independent loss clocks and subtract those losses afterwards. The same calculation with $1-\rho_+$ bounds the probability of producing a test copy with a matching tip.

A wall stroke, direct capture of the exact copy, next stroke and two new links produce $B$. Each stroke has probability at least $\min_k V(k)>0$. The entire path also fits with a second clamp present. Send a tip variant to the second clamp from the new end. The slip and renewal probabilities in \eqref{d:I:eq:chem} and the preceding estimates give the optional two further measured changes and a clear rear position. Repeating the test with the new end as parent closes the preliminary history in the required physical starting state. The original constitutive wall was never empty. At $\ex$ two captures, two paid layers on each seat, a first correct maintenance lottery and the six paid shell additions have a positive joint probability. For instance, $a$ successive required additions, each at rate at least $\lambda$ in an independent window $t$, have joint probability at least $(1-e^{-\lambda t})^a$ before the separate holding factor is applied. The same contact geometry supplies the later test pairs.

\emph{Acquiring and exercising control.} Include the independent first-layer and copying factors in \eqref{d:eq:layout}. The connected apparatus can begin wet operation with blank data while the original individual remains in place. The upper training time is fixed, including rejected tests, so an intact pressure interval is enough. By Theorem~\ref{d:th:paid}, the measured preparation and covered entry contribute the actual factor $p_A$. Require a trapped primer and a first opportunity. At a reversal only the protected high decision permits the actual paired move in the catalytic program, and a live opposite test changes the protected exchange action. Equation~\eqref{d:eq:strobe} implies that, for a common-noise comparison of the two inputs, the chance of obtaining both intended reports is at least $1-2\epsilon$ by a union bound. Under the learned rule their committed choices differ. The favourable signal association therefore concerns the real compulsory setting. Only the actual path is observed in the matched event.

For $I$ omit the side recess if desired and require the first turn with conditional factor $u l_i/2$. For $R_m$ require the additional site and capture after each service. The new pellet is at the same inlet before the next independent challenge. The conditional factor at each step is at least $u q l_i/2$, including the relative fair draw and the local learning and physical requirements. This gives \eqref{d:I:eq:form}. The constant $c_*$ can be the product of the applicable geometry probability, lower adhesion coefficients, absence and bond factors, and the finite startup factors just derived, including holding through each earlier service. In particular it depends on neither $m$ nor any future choice of correct response. Multiplying failure probabilities across independent regions and applying the union bound finishes the probability assertion.
\end{proof}

\noindent\textit{Scales and shared inputs.} 
With $y=x$ the catalytic powers are $1,2,d+1,d+2$. When $y$ is fixed and positive, the powered histories have the two-grain onset of the protected program even with the hardware factor included, since \eqref{d:eq:layout} can be kept bounded below as $L$ grows at fixed accuracy. In particular, with $nx\to\infty$ and $nx^2\to0$, the probability of reconstruction without an assessed spare tends to one. With $n x^2 y^{d-1}\to\infty$ and $n x^2 y^d\to0$, an initially powered turn can appear without two renewably funded turns. The primer can fund the first turn before internal production is available. Passive assessed changes can already have occurred in the initial pulses.

For a prescribed confidence $1-\delta$ in seeing $R_m$, a sufficient region count with independent inputs is
\begin{equation}\label{d:I:eq:n}
 n\ge\frac{\log(1/\delta)}
 {c_* (p_0^{D_0}/2) x^2 y^d\gamma_0 p_A (u q l_i/2)^m}.
\end{equation}
The construction can require a very large number of regions. Estimating actual abundance also requires measurements of the growth law.

Condition on the shared sequence of loads during acquisition and use. Put $s=x^2y^d$. By the deposition bounds, the required material pattern has probability at least $a s$ in every region, with the same positive constant $a$ for all drive sequences. The mean over regions of the conditional subsequent success probabilities given their respective patterns is a random $Z\in[0,1]$ with $\E Z\ge h>0$ for fixed $m$ by the same unconditional product bound. Then $\PP(Z\ge h/2)\ge h/2$. Conditional on the common drive, the local clocks are independent. Using $\prod_i(1-p_i)\le e^{-\sum_i p_i}$ gives the lower bound
\[
 (h/2)\{1-\exp(-n a s h/2)\}.
\]
This recovers the scope of \eqref{d:vtag:59}. One common gate with opening probability $1/2$ can cap joint appearance at $1/2$ regardless of $n$. Convergence to probability one requires independent regions or another argument establishing uniform conditional success.

\noindent\textit{Simultaneous cost and clock bounds.} 
The constants of \eqref{d:I:eq:body} can use $\lceil\log_2L\rceil$ identical contacts at energy $k_BT\log 2$ per matched position, so $j\in[0,\log 2)$. Budget a whole-line mechanical stroke in units comparable to $L(1+\log L)$, including the shear work and a separate output for compression. Count one work packet per charged addition and the full contact work on release. Use the fixed growth windows above before the short strain, strobe, repair and transfer intervals. With $P$ common periods including the capped wet frames, fixed $d$ and a fixed number of sites for components and assays per period, there are at most $c_1 P(L+2)$ attachment, growth, capture and disposal steps, each using at most $c_2(1+\log L)$ contact units.

Supplying idle power to $O(L(1+\log L))$ contacts for a duration $O(P L)$ can cost $O(P L^2(1+\log L))$. Include reservoir fills, counters, electric reads and all obsolete buffers and test chambers separately. In particular use fill intensity greater than $W_C\log(2J W_C/z)/t$ for $J$ required monotone fills of length $t$ with miss allocation $z$, by subdivision into $W_C$ intervals. The inlet clips on reaching its cap. Include the peak supply even though the number of admitted packets in each such fill is at most $W_C$.
Bounding expected offers or the intensity of a Poisson input does not impose a hard cap on the number emitted. Only accepted units count towards the capped inventory.

With intensity above this bound the chance that any required fill misses one of its subintervals is at most $z/2$ by the union bound.
Let $T_A\le c_A(L+2)$ include the fixed wet frame list and all grace times on $\cat$. Take pressure leak less than $b_0/(2c_A(L+2))$ and impose the corresponding operating-period inequality. Choose the earlier formation loss rates at most a constant over $L+2$ on the long waits. The rates in the short windows are chosen on their own time scales. Fix the $K$ and $W_C$ choices of Theorem~\ref{d:th:paid}. In $\ex$ use a fixed physical clock at fixed accuracy or allow the same larger resource bound. For fixed $M$, including the cavity growth and all active clocking in Lemma~\ref{d:lem:assemble}, there are finite constants such that, for $n$ regions in parallel and $P\ge1$ periods,
\begin{equation}\label{d:I:eq:budget}
 \begin{split}
 \text{work and admitted material}&\le C_1 n P L^2(1+\log L),\\
 \text{simultaneous storage}&\le C_2 n L^2(1+\log L),\\
 \text{elapsed time}&\le C_3 P (L+2).
 \end{split}
\end{equation}
The bounds allow for the copied slab, control and width-dependent clocking since any fixed power of $\log L$ is $O(L)$. Use capped admissions for hard bounds. Count the inoperative regions too. The bare formation process alone uses only $O(n L(1+\log L))$ material and storage at fixed $P$. Increasing stock incurs at least the full additional cost of hardware and filling, and requires the bounded access time and cost assumed in Section~\ref{d:sec:flow}. In this construction the finite per-size rate and power ceilings can grow with size, and the extra switching intensity can decrease. Equations \eqref{d:I:eq:n} and \eqref{d:I:eq:budget} are resource statements in those units.

\noindent\textit{An alternative wet calibration.} 
A simple contact path as in Lemma~\ref{d:G:lem:imprint} can correct an unknown lead orientation without supplying a program. Let adjacent orientations be $\sigma_i\in\{-1,1\}$, and a wet relative contact lock be $\ell_i=\sigma_i\sigma_{i+1}\epsilon_i$, with conditionally independent error signs $\epsilon_i$. A raw end bit propagated with those signed couplings accumulates $\prod_i\ell_i=\sigma_0\sigma_d\prod_i\epsilon_i$. Interior polarities cancel. The chance of the intended relative orientation is $(1+\prod_i\E\epsilon_i)/2$ on completed locks. A sufficiently strong finite pulse, the growth costs and an actual calibration are still required. Both polarities can be tested during the wet trials before fitting. Such a path by itself has no route segment, four-row read, AFM validation or successor update. The proof of Theorem~\ref{d:I:th:forms} uses the full random circuit and the acquired physical table.

\subsection{Contributions to long service histories}\label{d:I:sec:joint}

The probability of assembling a particular control program matters even when other programs can form. We first consider the whole ensemble. We then calculate the part carried by the complete integrated organisation, including the cost of reaching its first covered row. This avoids inferring that the most capable apparatus must be the one most commonly found on surviving paths.

\subsubsection{Which competitors can be excluded?}

Use one slot and the fixed two-position geometry with the independent flag laws. Exclude shorted or parallel paths as specified in Section~\ref{d:I:sec:counts}. Treat a miswired layout as a real physical system subject to the same shutters, terminal detents, first-principles energy guards and compulsory hazard windows. Its controller may waste all its resources or act at lower cost than the learning program. Use a finite alphabet of geometries, types, commands and phase slots at fixed size with fresh independent drives. This is possible with the discrete bands in Section~\ref{d:I:sub:stack}. Extra clocks after the fixed window cannot affect its output. Every circuit, including an ill-formed one, has finitely many physical latch states at the strobe. The calculations below concern this law. Continuous random rate mixtures can have a different power of $r$.

\begin{lem}[Bounds even with unknown wiring]\label{loc:core-occupancy-213}\label{d:rI10}\label{d:I:lem:all}
Take a common terminal law and an unobstructed passive hold. Make all passive prefix survival factors compulsory also on powered routes, or use the least costly passive latency, with extra interfaces able only to lose time and work. If the final \emph{physical setting} does not depend causally on the current sign, the one-period value is at most $b$. Allow unrestricted histories on the specified ports. Assume that the opening opportunity is independent of the drive and that the late potential receipt is independent of dispatch and service. On a connected producing patch, every policy then satisfies the upper bound
\begin{equation}\label{d:I:eq:alltop}
 \PP(F_r\mid\text{entry})\le
 \max_h (\mathcal T_1(D_i)^r\one)_h \le C\lambda_1(D_i)^r .
\end{equation}
Without a producing connection, the upper bound is $b^{\max(r-1,0)}$. The bounds include any policy learned before the current draw.
\end{lem}
\begin{proof}\label{loc:core-occupancy-221}
In $\cat$ use the pair of tip and repair detent as the setting. In $\ex$ use the routing parameter, retaining the actual sampled lottery as a terminal race. Couple opposite sign draws and all preterminal random seeds, including any symmetric sign-switch times. In $\cat$ the two signs are still opposite on arrival at the terminal races. In $\ex$ retain opposite splits. The fresh terminal noise is then integrated independently of the paired prefix. A fixed common setting on both live branches gives at most the better of the two fixed-setting averages in \eqref{d:eq:b}, with its actual terminal switch law, by deleting all avoidable costs.

If only one branch is live, extend the other with the same setting and the nonnegative potential terminal probability. Any unavoidable common prefix hazard is sampled before this argument or included as an independent factor. Thus the bound is exactly the passive value on aligned geometry. Strain that changes the seating in response to the sign counts as a causal dependence even in the absence of a processor. With residual disagreement probability $\beta$, the same comparison adds at most $(D_i-b)\beta$ if the common caps hold conditional on the coupled prefixes. Alternatively, use \eqref{d:G:eq:dose} with its separate switch allowance and the detent-only envelope.

For the comparison over several periods, put $v=D_i$. At each reached history let $m$ be the service mass and $r'$ the part ending with a usable pellet. From empty one has $m\le b,\ r'\le bq$. From full, let $a\le u$ be the probability of paying for an opening. The passive and powered service masses are at most $(1-a)b$ and $av$ by the conditional terminal ceilings. A powered service uses the pellet, so only a late potential receipt can end that branch full. Consequently
\[
 m\le (1-a)b+av,\qquad r'\le(1-a)b+avq.
\]
These inequalities still hold if a failed compressor loses the receipt. A wholly severed inlet can be given an independent potential receipt that is never realised.

Write $V_0,V_1$ for the ideal remaining survival values, empty and full. Starting from $(1,1)$ they satisfy $0\le V_0\le V_1$ and $bV_1\le vV_0$. Indeed, put $W=(1-q)V_0+qV_1$. The next pair is $bW,(1-u)bV_1+uvW$. The second component is at least $bW$ and at most $vW$ since $bV_1\le vV_0\le vW$. This proves both inequalities inductively. The actual continuation is at most $mV_0+r'(V_1-V_0)$. Substitution gives at most $bW$ from empty and $(1-a)bV_1+avW$ from full. The last expression increases with $a$ since $vW\ge bV_1$. Taking $a=u$ proves the first inequality of \eqref{d:I:eq:alltop} by induction over actual histories. The average includes private randomisation and its outcomes. The positive eigenvector comparison proves the second inequality. With no production, after at most one powered service every remaining step has ceiling $b$, giving the stated finite-use bound.
\end{proof}

Optimisation across paid schemes allows more actions than the timing question in Theorem~\ref{d:th:ind}. As in Proposition~\ref{d:G:prop:tree}, for a fixed finite architecture enumerate admissible initialised transition tables and maximise the sum of their kernel products over the actual layout prior. In the full-history relaxation use \eqref{d:eq:dp} with zero immediate reward and the indicator of the required outcomes at the leaves. Include hidden guards, paid failures and physical randomisation in the kernels. The enumeration must assign the same choice to histories sharing a controller input. In particular, if the layout itself is unobserved, one cannot maximise separately on each layout before taking the prior average.

The material retest in Section~\ref{d:sec:seat} illustrates the consequence for unselected sites. If the alternative wiring is available on the same layouts, with the same entry law, its weak service gains survive averaging. A strict gain on a set of positive entry mass then yields a strict ensemble gain. With different formation costs or probabilities one must include those differences in the entry sum. Omitting the retest forfeits certification of the full learning event. Conversely, a transducer implementing exactly the same paid state transitions matches the integrated program on all outcomes for the same entry law.

\subsubsection{A duration law without selecting the successful patches}

Fix the hardware size and all input laws except $x,y$. Put $s=x^2 y^d$, $a_\cat=1$, $a_\ex=2$. Let $P_r$ denote the probability of actual founding support and required initial service, followed by $F_r$, in one unchosen region. No additional learning state is required. Keep every live commissioning failure, every malformed controller and every passive outcome. For $\cat$ require the same first pressurised boundary throughout, and for $\ex$ the founding pair. Denote by $P_r^{\rm int}$ the joint contribution from layout $\mathcal L$, requisite sites including the producer, working links, the prescribed startup with covered acquisition and then \emph{all} physical services, including possible later loss of the apparatus. Use the actual acquisition distribution with a primer. Include its probability in that entry. Let $P_r^{\rm ver}$ be the submass retaining the verified transactions on every deployment. These probabilities are never divided by entry probability.

\begin{thm}[Formation versus duration]\label{loc:core-occupancy-248}\label{d:rI11}\label{d:I:th:duration}
From the finite transition laws, their support and comparisons of component roots in the above ensemble, one can compute roots and integer multiplicities $(\lambda_j,k_j)$ for $j\in\{\mathrm{all},\mathrm{int},\mathrm{ver}\}$. The subscripts refer to all service histories, those entering by the specified construction and those retaining the verified transactions on every deployment. They satisfy
\[
 b<\lambda_1(l_i)\le\lambda_{\rm ver}\le\lambda_{\rm int}
 \le\lambda_{\rm all}\le\lambda_1(D_i)<1.
\]
Write $\mathcal E^j_r$ for the event counted by $P_r^j$ and $H_r^+$ for a returned full endpoint. Let $J_r$ count correct powered turns with fresh production on these paths, as in Corollary~\ref{d:cor:marks}. At fixed size, uniformly for $0<x\le x_0$, $0<y\le y_0$ and all sufficiently large $r$,
\begin{align}
 P_r&=\Theta\left(x^{a_i}b^r+s\, r^{k_{\rm all}-1}\lambda_{\rm all}^r\right),\label{d:I:eq:all}\\
 P_r^j&=\Theta\left(\pi_{\rm hw}\gamma_0 p_A s\,r^{k_j-1}\lambda_j^r\right)
 &&(j=\mathrm{int},\mathrm{ver}),\label{d:I:eq:typed}\\
 \PP(\mathcal E^j_r,\ J_r\ge\kappa_j r,\ H_r^+)
 &=\Theta(P_r^j) &&(j=\mathrm{int},\mathrm{ver}).\label{d:I:eq:joint}
\end{align}
In \eqref{d:I:eq:typed} the common deployment rule uses greedy timing. The upper bound in order applies to every deployment schedule for that program on those entries. For every history-dependent policy on the ports, an upper bound for \eqref{d:I:eq:all} is $C(x^{a_i}b^r+s\,\lambda_1(D_i)^r)$. For the entire class without effective causal response, the best order is $\Theta(x^{a_i}b^r)$. The contribution from the complete program alone therefore eventually exceeds the entire latter class, for any fixed positive $x,y$ and working layout probability.
For the grip variant the lower order uses $\lambda_1(l)$, and the typed full-endpoint count of \eqref{d:I:eq:joint} holds in the indicated regimes $l>2/3$. For the full ensemble at $u,q=.995$ or $.999$ in the examples with the indicated $l$ bounds the contribution with at least $r/16$ appropriate powered changes and new production has the order of the second term in \eqref{d:I:eq:all}.
\end{thm}
\begin{proof}\label{loc:core-occupancy-265}
For the two typed quantities, the entry calculation through the primer in Theorem~\ref{d:I:th:forms} gives positive mass of order $\pi_{\rm hw}\gamma_0 p_A s$. For each specified working realisation, retain its actual entry vector. The two roots are $\lambda_1(\rho(A))$ for the operative and verified matrices respectively, and their multiplicities come from the powered blocks of Theorem~\ref{d:th:ind}. A finite union uses the largest root and then the largest multiplicity at that root. Theorem~\ref{d:th:ind} and Corollary~\ref{d:cor:marks} give \eqref{d:I:eq:typed} and \eqref{d:I:eq:joint}. In the finite union one may use a smaller common $\kappa$ for the dominant members. Estimating both by the operative root would lose the distinction between local success and an entire history of well-founded decisions.

For \eqref{d:I:eq:all}, split the deposition experiment by the actual set of occupied trench and plant sites. If any required contact site is absent, at most one powered deployment is possible. Lemma~\ref{d:I:lem:all} gives total upper mass $O(x^{a_i} b^r)$. For a lower bound, take the founding wall alone or a covered pair with no connected trench, a passively aligned mounting and a supported founding history. The shutter remains closed, the physical seating remains and every subsequent passive period has probability $b$. The probability of this event is at least a constant times $x^{a_i} b^r$. A sign-independent passive design can realise this lower bound.

With both endpoints, the entire trench and the recess, the pattern has probability of order $s$. Retain \emph{every} realisation in this part of the deposition law. After deposition all rates, contact probabilities, learning and commissioning kernels in it are independent of $x,y$. The pulse ends before operation and the number of unretained grains is neither observed nor available as fuel. Form the block sum of the actual finite service matrices on this part, with the original entry submasses. Restrict to states reached from a positive entry. The upper and lower constants in the site probabilities multiply the corresponding positive entries uniformly.

This construction specifies $(\lambda_{\rm all},k_{\rm all})$ by Lemma~\ref{d:lem:order}, including any nonworking apparatus in those geometries. Its lower rate is at least $\lambda_{\rm int}$ by inclusion. That lemma gives the second term of \eqref{d:I:eq:all}. The comparison over arbitrary histories and the no-response bound follow by multiplying Lemma~\ref{d:I:lem:all} by the two site orders. Finally, $\lambda_{\rm ver}>b$ outweighs any fixed positive entry penalty.
For the grip extension retain actual re-engagement on the marked edges, with the physical retention draw included. The bound $1-l/2<l$ again places a marked edge in each dominant block. The factor and power argument therefore applies with $l$ in place of $l_i$. The following full-ensemble estimate uses the discounted continuation value of the remaining pellet, with $l$ in place of $l_i$ when binding is required.
\end{proof}

\noindent\textit{Counting physical changes across the unrestricted ensemble.} 
At high supply, a stronger count is possible for long \emph{untyped} paths, without restricting the circuit type. Define $J^{\rm phys}$ by requiring either powered seating of a different, physically strained tip on the same wall, appropriate for the new load in $\cat$, or an actual change to the appropriate routing detent in $\ex$. Require service and production. Keep the paid physical exposure and motion in $\cat$, where the controlled rear capture is the only dry path to another tip. Use only a functional count in $\ex$. This mark alone cannot certify a particular internal algorithm.

For $u=q=.995$ or $u=q=.999$ there is a $\kappa'>0$ such that
\begin{equation}\label{d:I:eq:phys}
 \PP(\text{founding service},F_r,J^{\rm phys}_r\ge\kappa' r)
   =\Theta(s\,r^{k_{\rm all}-1}\lambda_{\rm all}^r).
\end{equation}
Consider the part of the service mass that starts and ends full without the physical mark. Any appropriate powered change takes the only pellet. Returning full on such a service requires new production and hence gives the mark. On the remaining paths in $\cat$, the unchanged tip is appropriate on just one of the two fair draws, contributing at most $.819/2$ even with the best repair choice. Allow $.001$ for a cold terminal conversion and $.001$ for switches. In $\ex$ the corresponding fixed-setting ceiling is $(.95+.05)/2$ before the switch allowance $.001$. The same bounds cover choosing an inappropriate replacement. Thus in either case the indicated full-to-full mass is below $.507$. The restriction on the final stock matters. An apparatus with a failed compressor can serve once on its primer and finish empty.

Give every marked step weight $1/2$ and give a successor value $h=1$ when full, $h=.7$ when empty. Except on the unmarked full returns just bounded, a full start earns weight times successor value at most $.7$. With compulsory terminal ceiling $D_i$ the discounted row acting on $h$ is at most $R_i h$, where
\[
 R_i=.7D_i+.3(.507)=
 \begin{cases}.7261&(\cat),\\ .8178&(\ex).\end{cases}
\]
From empty, service has mass at most $.501\le .7R_i$, so the inequality holds there too. Iteration bounds the discounted service mass from unit entry by $R_i^r/.7$. On paths with at most $\lfloor r/16\rfloor$ marks the inverse discount is at most $1.045^r$, since $1.045^{16}>2$. In the stated examples $1.045R_i<u q l_i$, also with the indicated grip floors replacing $l_i$. The initial mass with complete support is at most a constant times $s$. Its service mass is bounded below by a positive constant times $s(uql_i)^r$ on the paid paths. Hence the fraction with few marks is exponentially small. Incomplete supports allow at most a single powered response, proving \eqref{d:I:eq:phys} with $\kappa'=1/16$. With one pocket, hard retention and no displacement on overflow, every subsequent deployment consumes the stored pellet. All but at most one of the marked pellets are then reused. Equations \eqref{d:I:eq:joint} and \eqref{d:I:eq:phys} answer different questions. Observing the latter alone does not identify AFM.

\noindent\textit{Threshold in volume and duration.} 
For any displayed joint event of one-patch order $p$, its independent $n$-patch probability crosses from absence to appearance as $np$ goes from zero to infinity. This follows from $1-e^{-np}\le1-(1-p)^n\le\min(1,np)$ for the exact probability. For $y=x$ and fixed hardware, compare a term with root $\lambda>b$ and multiplicity $k$ with passive service. Their ratio is between positive multiples of
$x^{d+2-a_i}r^{k-1}(\lambda/b)^r$.
Thus the crossover of orders is within a bounded additive error of
\begin{equation}\label{d:I:eq:cross}
 r_\times=
 \frac{(d+2-a_i)\log(1/x)-(k-1)\log\log(1/x)}
      {\log(\lambda/b)} .
\end{equation}
Indeed, the logarithm of the displayed comparison factor has slope at least $\log(\lambda/b)$ in $r$, and substitution leaves a bounded remainder. For independent $x,y$ use $T=\log(x^{a_i}/s)$ and replace the numerator by $T-(k-1)\log T$ when $T\to\infty$. A fixed entry penalty affects the bounded term and can dominate the actual waiting time at accessible volumes. The primary crossover uses the all-layout root. The crossover for the fully verified mechanism versus every blind patch uses the verified root. For one dominant irreducible family, $k=1$ and the catalytic coefficient is exactly $(d+1)/\log(\lambda/b)$ as in Theorem~\ref{d:G:th:joint}. Two different communicating blocks of root $\lambda$ linked by a one-way change can give $k=2$. For instance, the matrix with diagonal $\lambda$ and upper entry $\varepsilon\in(0,1-\lambda)$ has upper entry $r\varepsilon\lambda^{r-1}$ in its $r$th power. Dropping the logarithmic correction in that case would be incorrect.

The fixed-size spectral constants need not be uniform when $L$ also grows. The following bound holds in that joint limit without any assumption on mixing speed. From a filled entry, for the verified matrix with its actual states,
\begin{equation}\label{d:I:eq:uniform}
 [\mathcal T_1(l_i)^r\one]_1\one
 \ \le\ [\mathcal T_1(K)^r\one]_1
 \ \le\ [\mathcal T_1(D_i)^r\one]_1\one .
\end{equation}
Induct on \eqref{d:eq:T} using the two row bounds and scalar lower and upper continuation functions in each slot. The two positive scalar-model eigenvectors bound the outer quantities by constants times the corresponding roots raised to the power $r$. To require a full endpoint use the same induction starting at the indicator of a full slot. At high supply the uniform weight estimate after Corollary~\ref{d:cor:marks} also gives the linear count on this lower order. Thus in \eqref{d:I:eq:typed} one has a uniform lower estimate with $\lambda_1(l_i)^r$ and an upper estimate with $\lambda_1(D_i)^r$, retaining the entry factor. For example $n\pi_{\rm hw}s\lambda_1(l_i)^r\to\infty$ suffices for independent appearance of such verified paths at high supply with the other positive margins fixed. If $ns\lambda_1(D_i)^r\to0$, even the unrestricted powered count disappears. These bounds give no uniform conclusion for the intermediate interval.

\subsubsection{Scarcity of control material}\label{d:I:sub:dilute}

One cannot infer the cost of assembling the decision apparatus from the number of grains in its power connection. The following finite supply experiment accounts for both costs. Fix size, timing and the raw interaction rules. Place each localised adsorption opportunity needed for the first control layer on the same initial dilution scale $z_c$ with retention $1-e^{-a z_c}$, $a$ in a positive compact interval. Conditional type probabilities and subsequent bond probabilities are as before. Without a grain, a first-layer cell has neither a domain nor a template. Disable unsupported new columns. Count the initial contacts to each processor, monitor, sensor and actuator in the diluted positions. Later copying feed and mechanical pulse energies remain fixed for this experiment.

Let $\omega$ be a discrete completed hardware pattern before operations and $j(\omega)$ the number of initially occupied control positions. Include unsuccessful copies as patterns. Membership in the full implementation class can be taken to mean literal realisation of one of the compiled layouts, including every control and protection module. More generally, fix a finite interface specification listing the same registers, protected addresses, guards, measured receipts, clocks and debit events as outputs of the instruction machine. Compare on \emph{all} permitted raw input strings with private random bits also treated as inputs. Use exact finite registers, including trace updates at the stipulated precision. Declare compatibility only after comparing the stored data and the prescribed work and memory accounts at each phase. Agreement on a single realised service string would not suffice.

\begin{prop}[Formation price of the processing material]\label{loc:core-occupancy-318}\label{d:rI12}\label{d:I:prop:dilute}
For this finite version let $j_*$ be the least $j(\omega)$ among compatible layouts of positive conditional formation probability supporting the requisite connected entry. For any fixed $m\ge2$,
\begin{equation}\label{d:I:eq:dilute}
 \PP(R_m\text{ with a compatible full layout})
       =\Theta(x^2 y^d z_c^{\,j_*}).
\end{equation}
The value $j_*$ is finite, positive and obtainable by finite search. In particular with one shared dilution $y=z_c=x$ the exponent is $d+2+j_*$. For a single completely specified first-layer realisation it is enough to count its occupied cells. The probability of seeing at least one such full history in independent regions has threshold $n x^{d+2+j_*}$ in the common-dilution case, at this fixed physical size.
\end{prop}
\begin{proof}\label{loc:core-occupancy-326}
One finite procedure for the interface test pairs the two machine states after reset and visits their reachable product on each admissible next raw port word, coin word and physical receipt. Reject any discrepancy of the specified outputs or state checks at the corresponding tick. The number of distinct pairs cannot exceed the product of the two state counts. Revisiting a pair adds no new information. Equality follows by induction over strings. The target of this comparison is used only by the analyst. No material is selected or discarded by this algorithm during formation.

Positivity of physical entry for the discrete support law follows by reachability along guards with positive race support and the stated time windows, or can be required by the explicit contact construction. Restrict exact search to the discrete hard-yield design and explicit positive-rate bands, with binary guard outcomes and fixed slots. The copied layout of Lemma~\ref{d:lem:assemble} is compatible. An empty layer has no writable segment and fails this test. Hence $1\le j_*\le D_0$ when $D_0$ counts at least the number of specified positions.

With $z_c$ bounded above, the probability of each specified initial presence lies between positive multiples of $z_c$, and the probability of each specified absence has a positive constant lower bound. Conditional type, bond and later copying probabilities for each supported pattern are positive constants at fixed size. Thus a particular compatible hardware pattern costs order $z_c^{j(\omega)}$. Sum over the finite possibilities for the upper estimate, applying the power path and compression necessity in Theorem~\ref{d:I:th:forms}. For a minimising pattern use the same paid acquisition and turn lower bound. This proves \eqref{d:I:eq:dilute}. The last assertion follows by independence. If subsequent growing positions are independently diluted too, count each required initially scarce admission in the finite support history instead. For example, with $J$ indispensable one-use arrivals under dilution the joint probability of those admissions is of order $z_c^J$ for a fixed number of windows per site. This estimate is not uniform when $J$ diverges.
\end{proof}

There is a corresponding duration formula. Let $\Omega_+$ consist of the fully connected, producing patterns with positive entry and positive service root. At fixed size write $j_\omega$ for their initial control counts and $(\lambda_\omega,k_\omega)$ for their own service-block data including all reachable entry states. Applying Lemma~\ref{d:lem:order} to each disjoint pattern gives
\[
 P_r=\Theta\left(x^{a_i}b^r+
   x^2y^d\sum_{\omega\in\Omega_+} z_c^{\,j_\omega}
                 r^{k_\omega-1}\lambda_\omega^r\right).
\]
Here the passive term can use an empty control layer, whose probability is uniformly positive. A block with zero spectral radius vanishes after finitely many steps. On compatible entries the corresponding verified expression uses their own restricted matrices. In the common-dilution case the logarithm of each term relative to the passive term, up to a bounded error, is
\[
 r\log(\lambda_\omega/b)
 -(d+2+j_\omega-a_i)\log(1/x)+(k_\omega-1)\log r .
\]
Under a single local law the implementation most likely to assemble may differ from the one contributing most to long service.

\subsubsection{Failure, recovery and loss of the mechanism}

Suppose an independent link breaks permanently after any successful dry service with probability $1-\chi$, $0<\chi<1$. A break disables active deployment and the pellet circuit without venting the seal. On every aligned operative return it leaves the supported passive course with probability $b$ per subsequent demand. This uses the actual installed positions. On a damaged branch we require only the previously established blind upper bound on service. Let $f_t$ denote the unbroken-process probability of staying operative through $t$ from a working entry. Then the contribution of paths remaining operative until break or the final horizon is exactly
\begin{equation}\label{d:I:eq:wear}
 \chi^r f_r+(1-\chi)\sum_{t=1}^r \chi^{t-1} f_t b^{r-t}.
\end{equation}
For an upper bound replace $f_t$ by the entire unbroken service probability. Both have order $t^{k-1}\lambda^t$ for the operative mechanism. The same calculation holds on the verified component with its own order, treating later passive service separately from retained capacity. Summing the geometric series with polynomial weight proves
\[
 \Theta\left(
 \begin{cases}
 r^{k-1}(\chi\lambda)^r & \chi\lambda>b,\\
 r^k b^r & \chi\lambda=b,\\
 b^r & \chi\lambda<b .
 \end{cases}\right)
\]
At equality the sum of $t^{k-1}$ is of order $r^k$. Above the threshold, retain the paths without a break for a lower bound with the full turn count, which still has the same order. Below threshold the probability of a positive fraction of turns in a long successful run tends to zero since it requires survival of the link for a positive fraction of the horizon. For the untyped law, a lower bound of the same order at criticality requires a comparable passive fallback from a dominant family. It holds if a break preserves an aligned hold on a positive proportion of that family's successful endpoints. Otherwise evaluate the actual block with its break edges. A break that destroys the boundary gives no passive tail.
In the subcritical case $\chi\lambda<b$ the suppression of a positive fraction of turns is exponential. The required uninterrupted fraction restricts the contribution to the tail of the same geometrically decreasing sum, up to its fixed polynomial factor.

For production confined to powered service, use \eqref{d:G:eq:k} with the joint service and production marks. Its empty-start row can remain confined to passive operation even when each powered service replenishes the slot. The independent inlet formula \eqref{d:eq:T} does not describe that row. For a stochastic bypass with retention loss, for wear that can be repaired, or for multiple feedback stocks, form the exact product on the actual modes, including obstruction, recovery and producer marks, before using \eqref{d:eq:flow} or \eqref{d:eq:tilt}. The proof of the return formula did not require a constant-probability independent producer.

\subsection{From deposition to repeated protected revision}\label{d:I:sec:theorem}

The formation estimate and the return probabilities must refer to the same physical system. The result below starts with a site chosen before deposition and follows the apparatus that actually forms there through acquisition, service and further changes.

\begin{thm}[Scope of the integrated construction]\label{loc:core-occupancy-371}\label{d:rI13}\label{d:I:th:main}
For either plant under the confidence, horizon, bounded-port, independent deposition and contact hypotheses of Sections~\ref{d:I:sec:question}, \ref{d:I:sec:medium} and~\ref{d:I:sec:counts}, use the bounded paid words of Section~\ref{d:sec:learning} with stationary calibration. Theorem~\ref{emerge} holds with the following simultaneous conclusions on the same initially unselected site.

\emph{Formation and change.} For each $L$ one finite choice of resources, cavity and positive rates with strict margins realises the probability bound \eqref{d:eq:formation} for every finite $m\ge2$, together with the site upper bounds of Theorem~\ref{d:I:th:forms} and the costs in \eqref{d:I:eq:budget}. With the first-layer feed also diluted as in Proposition~\ref{d:I:prop:dilute}, the processor contributes the additional exponent $j_*$ at fixed size. The conditional guarantees of Theorem~\ref{d:th:paid} apply at each relative draw, including the two protected segments, paid deletion, retained surrogate fraction above $.99$, four physical floors, selection against the paid direct and additional-trial programs, correction and restoration. The spare acquires the necessary material role in $\cat$ and the lottery changes on the retained pair in $\ex$. The lifetime and deterministic certification qualifications are those of that theorem.

\emph{Supply and duration.} Start each product from its actual unnormalised entry row, including cases in which acquisition fails but service continues in the primary law. At each fixed installation, \eqref{d:G:eq:k} gives three ordered products, one each for primary service, operative return and verified return, with the corresponding restrictions of Lemma~\ref{d:lem:finite}. For each event separately, take the geometric factor of each fixed product law and then the supremum over eligible installations. Under the additive word, access and information hypotheses of Theorem~\ref{d:th:balance}, \eqref{d:eq:flow} gives that supremum. Equation~\eqref{d:eq:tilt} tests preservation of the unmetered factor on an accessible irreducible fixed-policy block. Table~\ref{d:tab:enclose} distinguishes the single-slot root from the unmetered factor. For the independent inlet use \eqref{d:eq:T}--\eqref{d:eq:qc} on operative and verified components, Proposition~\ref{d:I:prop:strict} for immediate readiness or compulsory deployment, and \eqref{d:eq:wall} for optimal primary timing at every horizon in the stated numerical regimes. At $u=q=.995$, one slot suffices to exceed both locked ceilings with the same reports. At $u=.5,\ q=.60$ neither unrestricted factor is recovered.

With one slot the same law yields \eqref{d:I:eq:all}--\eqref{d:I:eq:joint}, the actual-turn frequencies and \eqref{d:I:eq:cross}. At fixed positive entry probabilities, the contribution of the complete verified program with $J_r\ge\kappa_{\rm ver}r$ and a full endpoint in \eqref{d:I:eq:joint} eventually exceeds the entire no-response contribution. Once supply ceases, a finite endowment permits only finitely many powered transfers. Independent permanent loss gives \eqref{d:I:eq:wear}. Positive support at each finite age coexists with zero probability of uninterrupted service forever.
\end{thm}
\begin{proof}\label{loc:core-occupancy-380}
In the entry product~\eqref{wholepath} choose the paid schedule of Theorem~\ref{d:th:paid} first, including its contingency branches. Then size the blank machine by Lemma~\ref{d:lem:assemble}, use \eqref{d:eq:layout} with error at most $1/2$ and charge copying, the independent collar and the work of Section~\ref{d:sub:bypass} through \eqref{d:I:eq:budget}. The activation yields and pulse energies put the ports in the same operating regime. The available slack permits positive auxiliary hazards. Insulation, symmetry and flag independence are structural assumptions. The neighbourhood assertion concerns only the strict inequalities in continuous parameters within that family. The clocks and layout law are fixed before any draw.

Restrict to the marked edge $u q A^+$ with $A=K$. At an occupied inlet the opening consumes one unit and the stroke supplies one. Thus even a single primer suffices to keep the initial positive level on this path. By \eqref{d:eq:k} the completed local turn returns the instrument to its covered class with the required evidence, vacant test site and restored operating resources. The fair reversal contributes $1/2$. Each step therefore returns at least $u q l_i/2$ of the mass to the joint funded class. This establishes the path used for the lower bound in Theorem~\ref{d:I:th:forms} for every finite length. The $m$-step lower bound thus includes the material and layout factors in \eqref{d:eq:formation}, the commissioning and primer probabilities at that entry, and the factor $2^{-m}$ for the reversals. For the unrestricted product Lemma~\ref{d:lem:finite} justifies the finite state and either return restriction. For the supremum over eligible installations retain every withdrawal and actual output to apply Theorem~\ref{d:th:balance}. In the independent case, production after service gives exactly \eqref{d:eq:T}, so Theorem~\ref{d:th:ind} and the exit calculation apply. Taking the full entry sum instead gives Theorem~\ref{d:I:th:duration}, Corollary~\ref{d:cor:marks} and the first-break decomposition above. The strict one-step bound $D_i<1$ excludes survival forever.
\end{proof}

\subsection{Formation, selection and the cost of large reserves}\label{d:sec:formationnew}
Theorem~\ref{th:mix} uses a filled-entry mass $\pi_B=\exp[-\kappa B^\gamma+o(B^\gamma)]$, $\kappa,\gamma>0$. It predicts concentration near $(2\chi n/(\gamma\kappa))^{1/(\gamma+2)}$ at balance and $\log n/\alpha$ in surplus. We give a physical source of this price and the resulting competition test.

\noindent\textit{An independent model of formation cost.} 
For $\gamma=1$, let consecutive passive cells bind at a boundary one at a time. At each position addition competes with capping and defective attachment at rates $k_a,k_c,k_f$. Each retained cell requires a second paid loading contact with probability $s$, for example $1-e^{-k_\ell \tau}$. A terminal cap after $B$ cells with all loads gives a constant times $(s k_a/(k_a+k_c+k_f))^B$. With finite slots for all races, multiply the addition factor by $1-e^{-(k_a+k_c+k_f)t}$. Width one and other required reserves can be grouped into a paid layer. We count imperfect cells as part of other layouts. This independent construction gives $\kappa$ without using operating lifetimes. A volume proportional to $B^\gamma$ with identical independent contact requirements gives the analogous formula when that geometric scaling is physically specified. We do not infer such geometry from a tail fit or permit sublinear formation work for a superlinear store. Probability price and incident work have different units.

\noindent\textit{Competition.} 
For two formation laws, let $Z_i(n)$ be the probability of entry followed by service to age $n$ and $R_i$ the unrestricted service factor for design $i$. Writing $D_i(n)$ for the cost relative to that factor gives the decomposition
\[
 \log\frac{Z_1(n)}{Z_2(n)}
    =n\log(R_1/R_2)-D_1(n)+D_2(n),\qquad D_i(n)=-\log[Z_i(n)/R_i^n].
\]
Include constant entry costs. For equal $R$ and an exponential formation price, the cost of a design with a genuine critical channel is asymptotic to $3(\kappa^2\chi/4)^{1/3} n^{1/3}$. A single irreducible surplus organisation with the same $R$ and a genuine depletion tail pays $(\kappa/\alpha)\log n$ to leading order. More generally, let $j=k-1$ be the degree of the accessible polynomial multiplying $R^n$. If the loss relative to $(1+n)^j R^n$ is $\widetilde D(n)$, direct division gives $D(n)=\widetilde D(n)-j\log(1+n)$. For common $\gamma$, this term leaves the critical ordering by $\kappa^2\chi^\gamma$ unchanged. In surplus the normalised loss is asymptotic to $(\kappa/\alpha^\gamma)(\log n)^\gamma$. For the raw mass use this ordering when the degrees agree or $\gamma>1$. At $\gamma=1$ compare $\kappa/\alpha-j$. For $0<\gamma<1$ the larger degree gives the greater contribution at equal $R$ when degrees differ. Ties at the stated precision need the actual lower-order terms. Different exponential factors dominate all these corrections. The ratios describe age-specific occupation per unit deposition under common independent removal with the timing and weights of Section~\ref{d:sec:pop}. All-age prevalence requires summing durations.

\section{Operation at an observation time}\label{d:block:18}
Which system are we more likely to find in operation at a randomly chosen time? The exponential rate ignores any fixed number of early periods. Each of those periods contributes to the probability of observing the system in operation. We give the exact comparison from a working start, a counterexample to the unrestricted rate argument and sufficient conditions that use only measured bounds.

\subsection{Ongoing formation, destruction and prevalence}\label{d:sec:pop}
For a cohort of age $r$, the entry row is propagated by $P^r$ before allowing for additional erosion. Under continued formation, occupation depends on \emph{all} ages. We derive the latter law from a finite drive with vacancies. There is no rule favouring a test, a correct answer or a named structure.

\noindent\textit{Site law.}  Consider a fixed number of mutually isolated cavities, each supplied by a finite local inlet. A successful terminal pressure or dual maintenance stroke holds a catch against the next wash. A missing stroke leaves it open. The wash exceeds the retention yield of an unlocked object and removes the entire body. Failed service thus causes physical removal. Load-independent erosion can also release a seated body between periods, with probability $1-\xi$, $0\le\xi\le1$, from an independent clock of rate $\lambda_d$ over time $t_d$, $\xi=e^{-\lambda_d t_d}$. An interrupted adaptive linkage alone need not release the wash catch. All supported disabled states are retained in $P$. The drive clears remnants and replenishes a vacant cavity before another blind deposition. Charge the water or carrier, ejection, recharging and deposits. Use the same laws for all occupied structures. No new individual inherits the previous one's age, capital or fitted information. A uniform adsorption trial and a bounded intake per site suffice. If an unsupported structure remains, keep its actual blocked residence in extra states until physical removal. The service score alone specifies no selection mechanism.

A cycle begins with a cleared vacancy. It includes a fully costed deposition and commissioning attempt, whether successful or not, the tenure of any admitted occupant until removal and clearance for the next vacancy. Failure at founding gives zero operating tenure. Write $\alpha_\omega=\pi_\omega\nu_\omega$ and let $d^0>0$ be the expected nonoperating time including failed attempts and clearance. Give every attempted operating period one unit of time, even when it fails, or use its actual duration column $d_\omega$. Padded occupation through the deadline is one physical realisation. For constant independent erosion let $Q_\omega=\xi P_\omega$. For other losses put the actual joint continuation matrix in $Q_\omega$. Assume finite expected cycle length, which follows here from $D_i<1$ and bounded preparation and wash times. Take the inverse below on states reachable from positive entry, with transient continuation there. Here the common strict ceiling $D_i<1$ gives transience on every row. Assume the charges per cycle are integrable. Let $c^0_\omega$ be the expected nonoperating charge conditional on layout $\omega$, and $c_\omega$ the column of expected operating charges per attempted step. Discrete clocks may be embedded in continuous time by counting their actual durations.

\begin{thm}[Physical population law]\label{loc:core-occupancy-410}\label{d:rS37}\label{d:th:pop}
For a measurable class $J$ of occupied states, let $d_{\omega,J}$ be its mean time per attempted step. The matrix $G_\omega$ counts expected visits before removal under the continuation law $Q_\omega$. Let $w_J$ denote mean time in $J$ per cycle and $w$ mean operating time per cycle. Then
\begin{align}
 G_\omega &=(I-Q_\omega)^{-1},\qquad
 w_J=\sum_\omega\alpha_\omega G_\omega d_{\omega,J},\qquad
 w=\sum_\omega\alpha_\omega G_\omega d_\omega ,\label{d:eq:w}\\
 \Pr_{\rm time}(J)&=\frac{w_J}{d^0+w},\qquad
 \Pr_{\rm time}(J\mid\text{occupied})=\frac{w_J}{w},\qquad
 \mathcal C_{\rm time}=\frac{\sum_\omega\pi_\omega c^0_\omega+\sum_\omega\alpha_\omega G_\omega c_\omega}{d^0+w}.
 \label{d:eq:pop}
\end{align}
Include removal work in the appropriate charge. Use $w>0$ when conditioning. In particular, with positive entry probabilities $a_J,a_B$ and positive mean tenures $T_J,T_B$ of disjoint entrant types counted to removal, $J$ increases its share relative to $B$ compared with their entry proportions exactly when $T_J>T_B$. It is more prevalent than $B$ exactly when $a_J T_J>a_B T_B$. It is a majority among occupants exactly when $w_J>w-w_J$. The same equations apply to the currently functioning mechanism by counting only its actual active states.
\end{thm}
\begin{proof}\label{loc:core-occupancy-423}
A reached step at age $r$ has mass $\alpha_\omega Q_\omega^r$. Summing the nonnegative time and cost rewards gives \eqref{d:eq:w} and the numerator of the cost rate by the convergent matrix geometric series. The cleared vacancy and fresh drive make the cycles independent with the same law. Apply the strong law to cumulative cycle length and reward and divide. The last incomplete cycle is negligible almost surely since integrability implies $\sum_n\Pr(D_{\rm cycle}>\epsilon n)<\infty$ for every $\epsilon>0$, so $D_n/n\to0$. Use the same argument for costs. This proves \eqref{d:eq:pop}, and the comparisons follow by cancelling denominators. They count occupation at a random time. For a stationary snapshot, sample each site's cycle with probability proportional to duration, then sample a time uniformly within the cycle. Translating time preserves this distribution by the renewal decomposition, or in the discrete chain by balancing visits and departures over a complete cycle. Across $n$ independent sites, the fraction in $J$ then has mean given by the first probability in \eqref{d:eq:pop} and variance at most $1/(4n)$, hence concentration. Synchronised deterministic restarts alone do not imply this snapshot law.
\end{proof}

\subsubsection{When active occupation exceeds a rival's entire tenure}
The inequality $L_F>R_B$ compares the long-run rates of the full device and its rival. Does it follow that the full device spends more periods active than the rival spends in service altogether? In general the implication fails. Even after losing the ability to change, a rival may continue to operate passively for many periods. Corollary~\ref{tenure} gives the exact comparison. We apply it to both devices and construct an exchange example in which the rankings reverse.
\begin{cor}[Occupation in the catalytic and exchange models]\label{loc:core-occupancy-429}\label{d:rS38}\label{d:cor:tenure}
Keep the declared identity, one initially primed slot, current service rules, independent erosion survival $\xi=.99$, unit padded periods and competitor class. A period is counted at its start even if that attempt fails. An empty store alone does not count as loss of the mechanism. Periods of supported operation after that loss count towards total tenure. Loss of grip is permanent for the mechanism in this comparison. Founding failure has no operating periods.

For each type $m$, let $\nu_m$ be its actual conditional working-start row of mass one. Let $P_m$ be its full, unweighted physical continuation law before the independent erosion. Include the real store, phases, records, contacts, relevant history and every supported disabled state. Service followed by a broken linkage goes to a disabled successor if support continues. Loss of the occupant has no operating successor. Multiply by the independent survival probability $\xi$ once per transition. Denote the column for the actually retained mechanism by $e_m$, with ones on retained states and zeros elsewhere. Each entry of $G_m$ gives the expected number of visits to a destination state from a specified start. Averaging over $\nu_m$ and summing over active states gives the mean number of active periods $A_m$. Summing over all operating states gives the mean total tenure $T_m$. Thus
\begin{equation}
 G_m=(I-\xi P_m)^{-1},\qquad
 A_m=\nu_mG_m e_m,\qquad
 T_m=\nu_mG_m{\bf1}.
\end{equation}

Comparing active periods of the full controller $F$ with all operating periods of rival $j$ gives the criterion
\begin{equation}
 A_F > T_j
 \quad\Longleftrightarrow\quad
 \nu_FG_Fe_F-\nu_jG_j{\bf1}>0. \label{d:ten:1}
\end{equation}

To see how passive service enters the comparison, order the states with the retained mechanism first and the permanently disabled mechanism second. The block $U_m$ describes returns to active service, $W_m$ transitions into disability and $V_m$ continued operation after disability. Write
\begin{equation}
 P_m=\begin{pmatrix}U_m&W_m\\0&V_m\end{pmatrix},\qquad
 \nu_m=(\nu_m^+,0),\qquad
 \eta_m=\nu_m^+(I-\xi U_m)^{-1},\qquad \mu_m=\eta_m/(\eta_m{\bf1}).
\end{equation}

Here $\eta_m$ counts expected visits and $\mu_m$ is the corresponding normalised distribution of active starts across the cohort's entire life. Use the actual occupancies, including early periods. Define
\begin{equation}
 a_m=\mu_m U_m{\bf1},\qquad
 h_m=\mu_m W_m(I-\xi V_m)^{-1}{\bf1}.
\end{equation}

Thus $a_m$ is the mean mass returned to another active start before erosion. Before applying the intervening erosion factor, $h_m$ weights the probability of entering supported disability by the full remaining tenure in that state. It accounts for correlations between the manner of failure and subsequent tenure.

\textbf{Necessary and sufficient condition.} From working starts, for every admitted rival separately,
\begin{equation}
 \boxed{\quad A_F>T_j
  \iff a_F>\frac{a_j+h_j}{1+\xi h_j}
  \iff h_j<\frac{a_F-a_j}{1-\xi a_F}.\quad} \label{d:ten:2}
\end{equation}

Equality gives equal tenures. Reversing the strict inequality reverses the comparison. The universal claim requires \eqref{d:ten:2} for \emph{each} admissible rival under its own physical starting distribution. If a rival attains the largest threshold on the right, exceeding that threshold is necessary and sufficient for strict superiority. For an unattained supremum, equality with that supremum can also give pointwise strict superiority. A uniform positive gap requires strict separation from the supremum. One must not replace the admissible class by a relaxation granting extra sensors, uncharged actions or different starting capital.

\textbf{Consequences of Theorem~\ref{d:th:sep}.} If $L_F>R_B$, the full active mean exceeds the rival's active mean. The rival's total tenure also includes the contribution measured by $h_j$. With $\sigma\le .05$, the full device spends more periods active on average than its rival spends in service throughout this strict regime in $C$. In $X$ the same conclusion follows under the sufficient conditions below, including the common numerical regime of Table~\ref{d:tab:high}. Equation~\eqref{d:ten:2} decides the comparison for $X$ even when the sufficient bounds are inconclusive.
\end{cor}\begin{proof}\label{loc:core-occupancy-471}
Apply Corollary~\ref{tenure}. Its active visit row is $\eta_m=A_m\mu_m$ in this notation. In particular
\[
 A_m=(1-\xi a_m)^{-1},\qquad T_m=(1+\xi h_m)A_m .
\]
The threshold for rival $j$ is $(1-1/T_j)/\xi$. Since $1\le T_j\le1/(1-\xi)$, this is a continuous strictly increasing function of tenure on a compact interval. Taking suprema therefore gives the stated distinction between pointwise and uniform gaps. Thus \eqref{d:ten:2} asks whether the full advantage in active visits exceeds $\xi\eta_j W_j(I-\xi V_j)^{-1}\one$, the rival's disabled visits. If a loss can be reversed, use the whole operator in \eqref{d:ten:1}.

By Theorem~\ref{d:th:sep} the conditional joint mass of rival service and retention at any active history is at most $R_B$, so $a_j\le R_B$. For $F$, requiring a paid opportunity, correct return, new supply and grip every period gives $A_F\ge\sum_{r\ge0}(\xi L_F)^r$, hence $a_F\ge L_F$. It follows that $a_F>a_j$ under Theorem~\ref{d:th:sep}'s strict hypothesis. The argument supplies no bound on $h_j$ in terms of the final expression in \eqref{d:ten:2}, establishing the distinction. In the special case $W_j=0$ the active comparison is sufficient.
\end{proof}

\phantomsection\noindent\textit{Occupied share and entry.} \label{d:num:C71}

In the common regenerative site law of Theorem~\ref{d:th:pop}, write $\pi_m$ for the actual probability per cleared site cycle of a type-$m$ working entry. Its operating weight is $\pi_m T_m$ and its active weight is $\pi_m A_m$. Divide by the common expected cycle duration including failed entries, vacancy, clearance and all other occupants. Thus, for positive entries,
\begin{equation}
 \begin{aligned}
 \text{F active outweighs j total}
 &\iff \frac{\pi_F}{\pi_j}>\frac{T_j}{A_F},\\
 \text{F total outweighs j total}
 &\iff \frac{\pi_F}{\pi_j}>\frac{T_j}{T_F}.
 \end{aligned}
\end{equation}

The ratio of active occupancy for $F$ to total occupancy for $j$ exceeds the entry odds precisely when \eqref{d:ten:2} holds. With equal entry probabilities, both active and total occupation of $F$ then exceed the total occupation of $j$. For whole-type enrichment use $T_F>T_j$. Comparing different sites with different renewal denominators would require both denominators. These results follow by multiplying visit weights by entry probabilities and cancelling the common denominator. The counterexample below concerns the first comparison only.

\subsubsection{A sufficient condition from measured bounds}\label{d:num:C86}

Use $H,J,B_i,D_i,\delta_s=.001$ from Lemma~\ref{d:lem:finite} and Proposition~\ref{d:prop:info}, $B_i=(H+J)/2+\delta_s$, and the unchanged grip ceiling $\sigma$. Let $\bar b$ bound the passive service probability after permanent loss. Then $T_0$ bounds the remaining passive tenure. For a changed setting, $a_*$ is the coefficient of active tenure and $h_*$ accounts for the remaining passive tenure in the upper bound proved below. Taking the maximum over the alternatives gives the tenure bound $T_*$ and its equivalent threshold $K_*$, defined by
\begin{equation}
 \begin{aligned}
 T_0&=(1-\xi\bar b)^{-1},&
 a_*&=\delta_s+H(1+\sigma)/2,\\
 h_*&=H(1-\sigma)T_0/2,&&\\
 T_*&=\max\left\{T_0,\frac{1}{1-\xi B_i},
                         \frac{1+\xi h_*}{1-\xi a_*}\right\},&
 K_*&=\max\left\{\bar b,B_i,\frac{a_*+h_*}{1+\xi h_*}\right\}.
 \end{aligned}
\end{equation}

Then every admitted rival has $T_j\le T_*$ and $K_*=(1-1/T_*)/\xi$. The directly usable \textbf{sufficient} condition is
\begin{equation}
 L_F>K_*. \label{d:ten:3}
\end{equation}

A valid stronger lower bound on $a_F$ may replace $L_F$ here. If only a uniform upper bound $h^{\max}$ and $a_j\le R_B$ are available, $h^{\max}<(L_F-R_B)/(1-\xi L_F)$ is another sufficient test by \eqref{d:ten:2}.

\begin{proof}\label{loc:core-occupancy-516}From a supported disabled start, the chance of another occupied period is at most $\xi\bar b$, so remaining tenure is at most $T_0$. Suppose remaining operating tenure from any active start is bounded by $T\ge T_0$ at a finite horizon. Aggregate the mass of all serviced changes at the current history before allocating the retention probability. If that mass is $t$, its expected continuation before erosion is at most $t[\sigma T+(1-\sigma)T_0]$. This remains true under the averaged retention condition since the coefficient of the retained mass is $T-T_0\ge0$. No separate retention bound for each branch is needed.

On the half of fresh draws that agree with the installed sign, every response is bounded by $H T$. On the opposite half the old setting gives at most $JT$ and a changed setting at most $H[\sigma T+(1-\sigma)T_0]$ in the preceding aggregate bound. Fresh noise occurs after choosing the action. The exceptional paths contribute at most $\delta_s T$. For the induction it suffices that the common upper bound dominate the one-step envelope
\begin{equation}
 1+\xi\left[\delta_s T+HT/2+
    \tfrac12\max\{JT,H[\sigma T+(1-\sigma)T_0]\}\right].
\end{equation}

Dominating its two affine branches is equivalent to $T\ge(1-\xi B_i)^{-1}$ and $T\ge(1+\xi h_*)/(1-\xi a_*)$. Include $T\ge T_0$. The smallest such scalar is $T_*$. Induction from zero future value, then monotone convergence, proves the bound for any history-dependent rival. The envelope allows favourable choices that need not be physically attainable. Applying the increasing map $T\mapsto (1-1/T)/\xi$ gives $K_*$ and proves \eqref{d:ten:3}. The envelope is nondecreasing in $\sigma$ on $T\ge T_0$ and in the passive ceiling, so the common ceilings suffice.\end{proof}

\subsubsection{Why the two devices differ}\label{d:num:C120}

Use $\xi=.99$, worst-case $\sigma=.05$, and the original passive ceilings.

Table~\ref{d:tab:grip} gives the one-step ceilings. Table~\ref{d:tab:tenure} shows which branch determines expected tenure. Allowing a changed setting matters much more in the exchange pair because a wrong setting is so unlikely to work.

\begin{table}[htbp]
\caption{Service and grip ceilings per period.}\label{d:tab:grip}
\centering
\begin{tabular}{@{}lrrrrrr@{}}
\hline
Plant&$H$&$J$&$D_i$&$\bar b$&$B_i$&$R_B$\\
\hline
C & .819 & .737 & .820 & .420 & .779 & .78105\\
X & .950 & .050 & .951 & .501 & .501 & .52350\\
\hline
\end{tabular}
\end{table}

\begin{table}[htbp]
\caption{Rival tenure bounds in periods and the implied probability cutoff.}\label{d:tab:tenure}
\centering
\begin{tabular}{@{}lrrrr@{}}
\hline
Plant&Disabled $T_0$&Stay&Change&$K_*$ \\
\hline
C & 1.711743 & 4.370820 & 2.894036 & .779000\\
X & 1.984088 & 1.984088 & 3.733549 & .739554\\
\hline
\end{tabular}
\end{table}

\emph{Catalytic compartment.} Even granting the worst admissible retention and passive service, the maximum comes from the unchanged-detent branch. Hence $T_j\le(1-.99\cdot .779)^{-1}$. For every $\sigma\in[0,.05]$, $L_F>R_B(\sigma)\ge .779$ implies $A_F>T_j$. This proves the comparison from working starts throughout the strict region for $C$. The proof uses the service ceilings for $C$ as well as Theorem~\ref{d:th:sep}. The ordering of two measured spectral radii alone cannot establish this result.

\emph{Exchange pair.} A change can leave the pair operating passively. The uniform sufficient condition is \eqref{d:ten:3}, with $K_*\approx .7395538747144$. Theorem~\ref{d:th:sep} only requires $L_F>.501+.45\sigma$. In the interval between these guarantees, the actual occupancies, or stronger estimates such as the refinements below, decide the comparison. The scalar cutoff comes from inverting this upper envelope. It is sufficient for the comparison, but need not be necessary for a given device.

\textbf{High supply and strong binding.} At $u=q=.999$ and $s=1-e^{-\kappa m}\ge.999$, $L_F\ge .999^3 l_i$. The margins in Table~\ref{d:tab:high} use the lower endpoint and the rival's upper bound. The first four numerical columns use rounding to the nearest displayed unit. The comparisons use rational inequalities.

\begin{table}[htbp]
\caption{Bounds from working starts. The last column gives a sufficient entry ratio rounded upward to six decimal places using the active bound before the commissioning discount.}\label{d:tab:high}
\centering
\begin{tabular}{@{}lrrrrr@{}}
\hline
Plant&$L_F$ floor&$A_F$ floor&$T_j$ ceiling&$.995$ times floor&Odds\\
\hline
C & .78763236921 & 4.540420 & 4.370820 & 4.517718 & .962647\\
X & .90727272909 & 9.823183 & 3.733549 & 9.774067 & .380076\\
\hline
\end{tabular}
\end{table}

Before the commissioning discount, these estimates certify the bounds $>4.52$ versus $<4.38$ and $>9.7$ versus $<3.76$. With a commissioning factor of $.995$, the ordering still holds even if the rival always enters from the same material opportunity. In $C$ the discounted lower bound rounds to $4.517718$, so the strict bound of $4.52$ periods applies only to working starts. Entry odds already including commissioning must not be discounted again. For $X$, $9.7/3.76>2.57$, so one entrant per two rivals still suffices. One entrant per hundred rivals cannot suffice. Even uninterrupted eligibility gives at most $1/(1-.99\cdot .951)<17.1$ periods, and each rival that enters service begins at least one period. These estimates give the working-start comparison used in Theorem~\ref{d:th:joint}.

\subsubsection{Using the timing of recovery to sharpen the bound}\label{d:num:C142}

The order of events gives a stronger certificate without requiring additional resources, sensors or programs.

\textbf{Separate stays from changes.} If the certified stay subevent keeps the seated foot without sliding, the normal binding hazard applies only to actual changes. This is the stay path in the two-position construction with the old detent held and no lateral break. If a supposed stay uses a slide and returns to its old position, one must count its true grip loss. Let $\ell_0$ be a lower bound on the probability of a stay without sliding on agreeing draws. Let $\ell_1$ be a lower bound on the probability of a paid change before grip on opposite draws. Use the actual uniform bounds on covered starts. The fresh fair draw gives the return lower bound
\begin{equation}
 \gamma=(\ell_0+\ell_1 s)/2,\qquad
 A_F\ge \frac{1}{1-\xi u q\gamma}.
\end{equation}

Indeed, the two subevents are disjoint, the change has successful grip with conditional probability at least $s$, and opportunity and a new receipt re-prime the counted successor. Multiply the bound at each covered start and sum over ages. For $\ell_0=\ell_1=l_i$ this suffices whenever $s>2K_* /(u q l_i)-1$. At $u=q=.999$ this test gives a cutoff of $.6286488002$ in $X$, compared with $.8143244001$ if every return incurs the loss associated with a changed contact. This quantitative improvement requires the demonstrated no-slide path.

\textbf{Include passive periods that preserve the apparatus.} Under the independent flags and the state-preserving bypass of Section~\ref{d:sub:bypass}, use a physical lower bound $\underline b$ for the full program's bypass. This is distinct from the \emph{upper} bound on a rival after disability. Use a valid uniform lower bound on retention after powered service, $\gamma$, at least $l_i s$ on the original lower event. Order the retained states by stock, empty first and primed second. Count a paid return even if no new unit arrives. A lower continuation matrix is
\begin{equation}
 K=\begin{pmatrix}
 \underline b(1-q)&\underline b q\\
 u\gamma(1-q)&(1-u)\underline b+u\gamma q
 \end{pmatrix}.
\end{equation}

From empty, the instrument bypasses and can receive a unit. From full, the unit remains in place if there is no opportunity. An opportunity consumes it before the next receipt. A failed operation has no counted retained continuation. These disjoint lower cases give a componentwise induction for each finite horizon over the covered histories, without assuming that all histories with equal stock have identical physical laws. From a primed start $A_F\ge (0,1)(I-\xi K)^{-1}{\bf1}$. Put $c=1-\xi\underline b(1-q)$. Inversion gives
\begin{equation}
 A_F\ge \frac{c+\xi u\gamma(1-q)}{
 c[1-\xi(1-u)\underline b]-\xi u\gamma q}.
\end{equation}

The denominator is positive since $K$ is substochastic and $\xi<1$. The right-hand side exceeds $T_*$ precisely when, for $u>0$,
\begin{equation}
 \gamma>\frac{c\{T_*[1-\xi(1-u)\underline b]-1\}}{
 \xi u(1-q+qT_*)}.
\end{equation}

The last equivalence tells us when the bounds certify the comparison. It characterises the physical system itself only if both bounds are exact. Equation~\eqref{d:ten:2} remains exact even when these sufficient tests fail.

For example, assume the conditions of Corollary~\ref{d:cor:marks}, the aligned bypass bounds and the no-slide stay just described. At high supply and strong binding the two-state lower bounds round to $4.566678$ periods in $C$ using $\underline b=.40$, and $9.966225$ in $X$ using $\underline b=.49$. The corresponding thresholds for $\gamma$ are $.779672$ and $.739987$. The high-supply comparison also holds without these refinements.

\subsubsection{An exchange pair with opposite rankings}\label{d:num:C183}

The following exchange pair meets the hypotheses of the rate comparison. To demonstrate the reversal in expected duration, we bound the active time of the full device from above and the total time of its rival from below. The parameters specify an admissible example within the model. The independent-inlet simulation uses a separate calibration.

\textbf{Physical admissibility.} Set $u=q=.999999,\ \sigma=0,\ \xi=.99$. The working start has one loaded slot. Use the routing lottery of $X$ with total rate ten over one unit of time, conditional probabilities $.95$ and $.05$ and a fresh fair relative sign. Include the costs of the common diagnostic, final seating and holding losses. The conditional matched-service lower value $g=.9498$ and passive continuation lower value $b_0=.4998$ are feasible. In fact $.95(1-e^{-10})>.94995$ and $(1-e^{-10})/2>.49997$. Subtracting $10^{-4}+10^{-7}$ still leaves both floors. Theorem~\ref{d:th:paid} allows the auxiliary errors, additional switch risk and common exposure to be made this small by choosing finite accuracies, fresh counts, holding rates and funding before operation.

The single shutter grip has no lateral damage. Fix the validation count $m$ first and choose $\kappa m=-\log(1-.5506)$. Every qualifying full change receives the installed-route pulses in Theorem~\ref{d:th:sep}. By taking the fixed final batch sufficiently large, one can limit the other coupled pulses to at most $10^{-6}m$. Alternatively, they can be absent during the coupled phase. Since $\kappa m<1$, increasing the pulse count by that fraction raises retention by less than .000001. Thus the probability of retaining grip after a slide is at most .550601. An unchanged seated foot needs no rebinding.

Every full attempt, including a stay, requires two closures with independent clocks. The first closes the active record path after commitment, with timeout probability .0048. The second restores the apparatus, with timeout probability .0018. These are separate parts of the existing episode and return latch. They can be realised by paid isolated closure strokes of integrated rates $-\log .0048$ and $-\log .0018$. The first fits the postcommit allowance of .005 and the second fits the separate apparatus allowance of .002. Their sum and the other small losses fit the .02 aggregate. All compulsory current work is still charged. Late closure permanently disables the active path. Service already delivered still counts. The event occurs independently of the sign, fresh terminal lottery and binding. Before the added grip the matched retained floor is
\begin{equation}
 g(1-.0048)(1-.0018)=.943539526272>.9281>.91 .
\end{equation}
This loss arises from physical re-engagement. It can occur even when the report is correct. It applies neither to the common terminal clock nor to a passive bypass.

The rival uses the same paid report and selects the indicated detent under the same deadline. Its matched-service lower bound $g$ includes the possibility of a report error. It can keep its detent and grip on a stay. It omits the private record work, giving no binding pulses on a slide. Its conditional retention on any serviced change is exactly zero. The same physical opportunities and external closing forces are available to both. The price difference is the actual cost of operations each executes, as allowed by Section~\ref{d:sec:seat}. No hidden grip observation is supplied. The passive tail after losing grip is ordinary supported service with probability at least $b_0$ per period. The same passive law satisfies the upper bound $b$, and there is no opportunity to restore the lost grip.

\textbf{Strict rate comparison.} Theorem~\ref{d:th:sep} gives
\begin{equation}
 L_F=.91(.999999)^2(.5506)=.5010449979085\ldots
 >.501=R_B .
\end{equation}
The full program therefore has the higher long-run rate, even after the common erosion factor is included on both sides.

\textbf{An upper bound on active time.} For a powered call on the agreeing half of the draws, allow a probability of .95 before closure. On the other half an unchanged wrong setting has mass at most .05. A changed correct setting with grip has mass at most $.95(.550601)$. The latter is larger. The choice occurs before the independent terminal noise, so a mixture cannot exceed this maximum. Take exceptional switch probability at most $2\times10^{-6}$ within the auxiliary budget above. Allow $3\times10^{-6}$ in total for nonoffers and exceptional switches. Rounding the grip allowance outward, every active row is bounded above by
\begin{equation}
 \widehat a=.95(.9952)(.9982)\{(1+.5506)/2+.000002\}+.000003
           =.7316851201388\ldots .
\end{equation}

An empty start has only the passive bound .501 before replenishment, which is smaller. Multiplying successive bounds and summing from the working start gives
\[
 A_F\le(1-.99\widehat a)^{-1}=3.6280293134\ldots .
\] This upper comparison includes every retained start, even when it subsequently fails.

\textbf{A lower bound on the rival's total time.} Restrict every active step to the offer, paid matched response, successful service and successful receipt. Requiring the receipt even when losing grip is conservative. Each half of the relative draws contributes $p=uqg/2=.4748990502004749$ before erosion. After a stay the next period is active. After a change it is the first passive period. A componentwise lower transition matrix, ordered active then disabled, is
\begin{equation}
 P^-=\begin{pmatrix}p&p\\0&b_0\end{pmatrix}.
\end{equation}
It describes a subevent of the rival's paths. The first row of the resolvent gives
\begin{equation}
 T_j\ \ge\ \frac{1+.99p/(1-.99b_0)}{1-.99p}
       =3.6437209699\ldots .
\end{equation}

Thus $T_j-A_F\ge .0156916564\ldots>0$. In \eqref{d:ten:2}, the rival's lower matrix has threshold above .7328841160, while the full upper bound lies below .7316851202. Here $p$ excludes the erosion factor, which is applied once per transition. This reversal does not imply $T_F<T_j$.

Rational Gaussian elimination gives the same values whether we solve for expected visits by rows or for expected duration by columns. The threshold inversion, common bounds, commissioning and prevalence comparisons and strict inequalities in this example all use rational arithmetic. For the exponential race, the first nine terms of the positive series give a lower bound for $e$. Only the displayed decimals are rounded. The proof uses no simulation.
\subsubsection{An increase in prevalence without preferential deposition}
Vary $q$ by changing only the isolated recess clock. Keep the deposition distribution, wet commissioning, opportunity process, other clocks and intake capacity fixed. Allow a fixed time for cleanup and refilling, independent of success and long enough to clear the largest possible residue of a failed attempt. Account for all unused charges. Let $J$ count a particular full layout after successful commissioning while its linkage and operating mechanism remain usable, including passive waits with an empty pellet slot. This is the actual re-engagement law on covered entries, including its later misleading certifications. A stricter count includes only verified calls. Only the analyst uses these labels. The inlet cannot access them. Let $a_J>0$ be its entry probability with a primer. Count unit padded periods and use the greedy policy for this layout. Assume $u,\xi>0$, $l>b$ and one slot. Put $M_q=\Tcal_1(A)$ in its actual version, including any grip losses in $A$. Normalise the conditional entry row on the full slot as $\mu_J$. The prefix occupation at these states is
\begin{equation}\label{d:eq:ton}
 w_J=a_J T_J(q),\qquad
 T_J(q)=\sum_{r\ge0}\xi^r\mu_J M_q^r\one .
\end{equation}
This excludes inactive time after a permanent loss while counting the whole last attempted period. The operative label is never reinstated by an unobserved repair. If a repair route exists, use the actual state reward in \eqref{d:eq:w}.

\begin{thm}[Supply-driven increase among all structures]\label{loc:core-occupancy-671}\label{d:rS39}\label{d:th:increase}
In the finite independent deposition law of Theorem~\ref{d:I:th:duration}, with all competing layouts and failures retained, the stationary fraction of $J$ among operating individuals and among all sites increases strictly with $q$ throughout $0<q<1$ for sufficiently small $s_0/x^{a_i}$. It can nevertheless vanish in the dilute limit. More generally, for any $q_2>q_1$ with positive denominators the occupied share increases between the two levels exactly when $w_J(q_2)w(q_1)>w_J(q_1)w(q_2)$. Where differentiable, the exact test for a positive derivative is $w'_Jw>w_Jw'$. For total site share, replace $w$ by $d^0+w$ including its derivative. Repeated advantage need not produce a majority.
\end{thm}
\begin{proof}\label{loc:core-occupancy-674}
Cross-multiplication of \eqref{d:eq:pop} gives the finite comparison. The quotient rule gives the derivative test. A strictly increasing function may have zero derivative at a point, so these tests answer different questions. Couple potential production flags using common uniform random variables. By the two-count induction, additional arrivals cannot decrease cumulative funded uses under the greedy policy. For fixed flags the returned vector is increasing with the number of uses since $A\one\ge l\one>b\one$. In particular, starting full with opportunities in both of the first two periods gives an increase of $A^2\one-bA\one\ge l(l-b)\one$ when the first capture changes from absent to present. The two opportunities have probability $u^2$. All other contributions are nondecreasing. Therefore
\begin{equation}\label{d:eq:der}
 T'_J(q)\ge \xi^2u^2 l(l-b)>0,\qquad T_J(q)\le(1-\xi D_i)^{-1}.
\end{equation}
Termwise differentiation is legitimate since at length $r$ the difference quotient of the mass is bounded by $rD_i^r$ using one potential uniform random variable per step and the uniform service ceiling conditional on the flags. Equivalently, differentiate the finite inverse. For a finite union of working starts use the minimum lower bound. Any additional covered starts without a primer also have nondecreasing returned mass. For a mixture including these starts, the lower bound on the derivative of the conditional mean is the displayed bound multiplied by the primed fraction.

Only connected producing geometries of total probability at most $C s_0$ can have $q$-dependent service. For arbitrary competing control, even if its response to a pellet is harmful, the same coupling gives
\[
 |w'|\le C s_0 \sum_{r\ge1}r(\xi D_i)^r
       =C s_0\frac{\xi D_i}{(1-\xi D_i)^2}.
\]
The bound uses hardware chosen before the independent flags, with no change of the implemented policy as $q$ varies. A fixed price or a reoptimised rival family requires its own derivative or finite difference. The passive founding geometry gives $w\ge c x^{a_i}$. Thus $w'_J/w_J$ has a uniform positive lower bound by \eqref{d:eq:der}, whereas $|w'|/w$ is bounded by a constant times $s_0/x^{a_i}$. Differentiating \eqref{d:eq:pop} shows that both derivatives are strictly positive, since $d^0$ is fixed here. This conclusion includes the effect of replacing vacated sites. No controller has been removed from the denominator.

On the other hand $w_J/w\le C'\pi_{\rm hw}s_0/[x^{a_i}(1-\xi D_i)]$ by the entry upper bound. It tends to zero when $s_0/x^{a_i}\to0$. This holds even with $q$ near one, and rules out asymptotic majority on that scale. A separate stationary snapshot of $n$ independent sites contains at least one active $J$ with probability $1-(1-w_J/(d^0+w))^n$. A large population can therefore contain many such devices even when their share is small.
\end{proof}

\noindent\textit{Counting operational receipts without verifying certificates.}  One can also count every measured engagement of the full layout on the producing geometry from the same material and primer gate, including commissioning mistakes. Let $a_g$ be the mass of its covered starts and $a_b$ the mass of all other measured starts there, including any later entries from those starts if their time is counted. On covered entries, the count stops if the physical latch fails permanently. If the same latch determines the count on the remaining starts, the absolute value of their contribution to the derivative is at most $a_b \xi D_i/(1-\xi D_i)^2$ by the coupling above. Thus strict increase still holds in the same dilution regime if
\begin{equation}\label{d:eq:receipt}
 a_b\,\frac{\xi D_i}{(1-\xi D_i)^2}<a_g\,\xi^2u^2l(l-b) .
\end{equation}
Use the same eligibility gate and prohibit new commissioning once dry. The covered event supplies $a_g\ge p_A a_{\rm material}$, $a_b\le(1-p_A)a_{\rm material}$ on that entry. For $u=q=.999$, $\xi=.99$ and $l=l_i$, it suffices to choose $1-p_A<10^{-4}$ by taking the three initialisation losses in Theorem~\ref{d:th:paid} below $10^{-4}/3$ each. The per-frame match probability remains above $.49$ and old duty is priced for the larger fixed schedule. This version does not require the population observer to infer which certificates were true.

\noindent\textit{When resources restrict the number of attempts.}  The drive above has no infinite store. At fixed size, the amount admitted during any formation or operating slot has a finite upper bound. A local tank of capacity $K_f$ can meet the chosen fixed startup dose if a vacancy waits $K_f/\gamma$ at fill rate $\gamma>0$ from empty. For random residual $h$ the wait is $(K_f-h)/\gamma$ and its expectation belongs in $d^0$. During operation, a separate inlet must meet the specified peak rate and energy requirements. Otherwise, include its actual reserve in the mode and suppress unfunded transitions. For instance, with recharge $z$ per period and demand $c_j$ at slot $j$, the guard is $h_j\ge c_j$ and the next stock is $\min(K,h_j-c_j+z)$. The pathwise constraint is exact by induction. With integer packets this is a finite product. A constant demand $c>z$ on every operating step bounds the duration by $1+\lfloor(K-c)/(c-z)\rfloor$ from full if $K\ge c$, regardless of the self-produced pellet. Spare resources on a different port cannot pay it.

For a shared finite feeder, retain the state vector of all sites, the stock and the actual priority rule or contact race. With finite state and equal durations, the transition matrix has a stationary occupation obtained on each accessible closed class by solving $\pi P=\pi$, weighting by first-hit probabilities from entry. Indeed, Cesàro averages on each irreducible finite class converge to its stationary row by the cyclic decomposition, and transients disappear. For unequal durations weight visits by mean residence time and renormalise. The independent-site formula need not hold for a coupled feeder. For a simple obstruction, let each active site require at least one new unit at a common deadline and the common inlet admit at most $k$ with no intervening storage. At most $k$ sites can succeed in that period for any policy. Even the best isolated-site law cannot imply a positive fraction of such simultaneous successes as the number of sites grows at fixed $k$.

\section{Entry, duration and the rate of change}\label{d:block:19}
The entry law and the operating law can favour different populations. We combine them using histories that are physically possible from the same starting state. This prevents a calculation from pairing a cheap entrance into one component with the long survival time of an inaccessible component.

\subsection{Physical marks in formation and occupation}\label{d:sec:joint}
Fix the size, contact and drive laws of Sections~\ref{d:sec:assembly}--\ref{d:sec:learning}, a finite store and a compatible supply of Sections~\ref{d:sec:flow}--\ref{d:sec:scarcity}. Include all competing actions or layouts at these ports. Keep the actual prices of failures and bypasses without recalibrating on survivors. Use the separate dry closure law only in the grip comparison. For a cohort, use the surviving edges $P_e$ of the actual fixed device with its memory, stock, obstructions and failures. For a site of age $r$ under the wash and refill law use occupation edges $Q_e$ and divide unit-time mass by $d^0+w$. Include removal in the future test whenever the removal process continues during that test. Measured marks can include a bit tracing actual subsequent use in a single slot. A hidden mark cannot control a command unless received through an allowed port.

Let $\omega$ index a disjoint initial pattern and entry state. Its unconditional mass $a_\omega(r)$ includes orientation, primer and the outcomes of commissioning. Charge failed attempts in the founding bill. Assume fixed positive support and $a_\omega(r)=\exp[-r\beta_\omega+o(r)]$. Fixed probabilities have $\beta_\omega=0$. With $x=x_0 e^{-\alpha r},\,y=y_0 e^{-\beta r},\,z_c=z_0 e^{-\gamma r}$ and other feeds fixed, the adsorption calculation gives
\begin{equation}\label{d:eq:entryexp}
 \beta_\omega=n_x(\omega)\alpha+n_y(\omega)\beta+j_\omega\gamma .
\end{equation}
The counts give the numbers of occupied sites of the respective types. The intensities vary between cohorts of different planned durations and remain fixed within each history.

\begin{thm}[Physical application of the entry and occupation law]\label{loc:core-occupancy-713}\label{d:rS40}\label{d:th:joint}
The path sum~\eqref{eq:Z} and the residue criterion of Theorem~\ref{paths} apply with these entries, the stated endpoint test and the joint restrictions on correct changes, future use and mean expenditure. Use \eqref{d:eq:charge} or \eqref{d:eq:pop} for the unconditional price. Only the performance numerator is restricted. Theorem~\ref{d:th:comparison} compares finite alternatives on these same factors. Without mark or endpoint restrictions, \eqref{d:I:eq:all} applies to the ensemble of Theorem~\ref{d:I:th:duration} with hardware size and all input laws except $x,y$ fixed. Under processor dilution keep the individual pattern weights. For other inlets use the actual entry and transition laws. Compare exact products for ties in exponential rate. With common erosion $\xi>0$ the age-specific log factor shifts by $\log\xi$ on unchanged terminal support. All-age shares are \eqref{d:eq:w}--\eqref{d:eq:pop}.

With the producing inlet and compatible entry of Theorem~\ref{d:I:th:main}, the full learner has the positive contribution \eqref{d:eq:formation} at every finite number of renewed turns. A law admitting no payment for the first turn has zero mass for that event. At fixed entry, service loses support beyond some finite age exactly when no successful cycle is reachable. Arbitrarily many renewed changes require a reachable circuit carrying their mark. Positive probability of service forever uses the closed-class test in Proposition~\ref{d:prop:access}. For varying stores the compatible tests are \eqref{d:eq:flow}, \eqref{d:eq:reset}, \eqref{d:eq:qc}, \eqref{d:eq:mod} and \eqref{d:eq:purge}. Under the single-grip conditions of Theorem~\ref{d:th:sep} at high supply, requiring $1/32$ renewed changes per period and two further changes at the endpoint admits a nonempty interval of entry prices and drive strengths with both strict exponential advantage and the population increases of Section~\ref{d:sec:pop}. For unrestricted competition, maximise over all eligible entries. A cheaper rival may have the advantage.
\end{thm}
\begin{proof}\label{loc:core-occupancy-718}
Theorem~\ref{d:I:th:main} supplies a common entry and service product. On any attempted installation the serial head can fail before or after actual delivery. The dry grip, if present, acts after that delivery and before the next opening. Retain each partially executed word together with its actual clipping and exposure. Lemma~\ref{d:lem:finite} allows the finite identification of histories without changing any future receipt, charge or action. Integrate subperiod times or use declared finite bins for measured times. Each graph now satisfies the fixed-capacity hypotheses of Theorem~\ref{paths}, with $J_e$ equal to the specified mark vector, a closed set of target means, and the actual further-test probability in $[0,1]$.

For a finite test at positive age, distinguish entries by formation cost, divide that cost by the age and add the result to the corresponding mean cost coordinate. A bounded founding bill leaves the shrinking-window exponent of Theorem~\ref{paths} unchanged. The admissible walk must reach its endpoint on the tested residue. The same test can be implemented by adjoining the residue and the visited components. The finite mass, log exponents, empty cases and appearance bounds follow. At a fixed age assign the reward for that age only in Theorem~\ref{d:th:pop}. A common erosion factor multiplies each age-$r$ mass by $\xi^r$ and the cycle denominator lies between the fixed positive preparation time and a finite uniform upper bound in the stated family. A changed endpoint or nonuniform destruction needs its own weights.

For a single turn, the founding branch uses its primer and one factor $u q l_i/2$. For zero turns, retain just the funded entry. For unrestricted marks the maximising continuing flow gives the log root by \eqref{d:eq:tilt}. Lemma~\ref{d:lem:order} supplies multiplicities. In the processor dilution model a producing pattern with fixed operating law and positive root contributes, up to bounded positive factors, $x^2y^d z_c^{j_\omega}r^{k_\omega-1}\lambda_\omega^r$. Thus the processor factor alone subtracts $j_\omega\gamma$ from its log rate under \eqref{d:eq:entryexp}. Sum disjoint contributions including the passive term before comparing durations. For fixed positive processor supply the factor is constant in $r$. Eliminating the store requires the feasible capital tours of Theorem~\ref{d:th:balance} or the real reset decomposition of Theorem~\ref{d:th:reset}. For the commuting inlet, conditioning on the flags alone leaves $A^N$ on the actual learned state, giving Theorems~\ref{d:th:ind} and~\ref{d:th:mod}. A pressure release does not reset a disabled controller.

For the last assertion take the high supply and dry grip parameters of Theorem~\ref{d:th:sep} with $\xi=.99$ and small positive $s_0/x^{a_i}$. The funded slot limits and capped admissions in \eqref{d:I:eq:budget} give a common finite work cap for the comparison, with the actual debits in \eqref{d:eq:work} on every path. Corollary~\ref{grip}, applied to the least working and rival entry prices $\beta_F,\beta_B$, gives a sufficient strict inequality
\begin{equation}\label{d:eq:jointgap}
 \beta_F-\beta_B<\log(L_F/R_B).
\end{equation}
For fixed formation probabilities, the left-hand side vanishes. Under common dilution even against a zero entry price it suffices to take the positive dilution rate below $\log(L_F/R_B)/(d+2+j_\omega)$ for the specified pattern. At each such finite setting apply Corollary~\ref{d:cor:tenure} with its separate qualifications and Theorem~\ref{d:th:increase} at sufficiently small relative entry. The exact comparison over all competitors uses the full maximum. Section~\ref{d:sec:comp} supplies the counterexamples to universal strict superiority.
\end{proof}

\subsubsection{Numerical consequences of the connected comparison}
Table~\ref{d:tab:jointcomparison} separates three predictions. The first two use the same policy and grip law, with independent erosion after service in the tenure calculation. The last uses the separate fissure law, under which damage can prevent a test receipt from arriving. The rows measure different outcomes, so their values cannot be multiplied together.

\begin{table}[htbp]
\caption{Outward bounds for the full program and its rival in the two applications.}\label{d:tab:jointcomparison}
\centering
\begin{tabular}{@{}p{.35\linewidth}cc@{}}
\hline
Comparison & Catalytic wall & Exchange pair\\
\hline
Per-period exponential factor for repeated service under the grip law, with $u=q=.999$ and $\sigma\le.05$ for rivals
& $>.787$ vs.\ $\le.78105$ & $>.907$ vs.\ $\le.5235$\\
Mean active periods for the full program versus \emph{all} rival periods from a working start, $\xi=.99$
& $>4.52$ vs.\ $<4.38$ & $>9.7$ vs.\ $<3.76$\\
Two-demand service from material entry under the fissure law, with $\theta=.40$ and rival discrimination $\Delta_f\le.03$
& $>.562$ vs.\ $<.543$ & $>.772$ vs.\ $<.730$\\
\hline
\end{tabular}
\end{table}

\subsection{A prediction from entry to the next revision}\label{d:sec:crossage}
An exponential factor alone can conceal a large cost of establishing a renewable organisation. The following comparison accounts for the additional material required at entry. It also shows how an organisation with an asymptotically better survival factor can still be rare in samples of finite age.

\noindent\textit{Independent physical design.} 
Use disjoint founding events. Let the competing entry have probability $a_P$ and unmarked service mass conditional on entry bounded above and below by fixed multiples of $b^n$. For example, take an aligned passive device with the ordinary compulsory service. Give the renewable class an additional structural factor $e^{-T_0}$ relative to $a_P$, up to constants bounded away from zero and infinity. This factor excludes the size cost. Examples are a fixed number of additional independently occupied contacts at small dose and the fully charged learning slab. Use the actual counts in \eqref{d:eq:entryexp}. Independently of the operating history, form the store by adhesion to successive available pockets until the first absent one.

Conditional on the presence of the first pocket, let $p_j$ be the conditional probability of adding pocket $j+1$ after reaching $j$. By the chain rule the mass at size $B\ge1$ is $(1-p_B)\prod_{j<B}p_j$. It equals $(1-p)p^{B-1}$ for every $B$ exactly when $p_j=p\in(0,1)$ at every step, as is seen by dividing successive tail probabilities. This includes independent adhesion. Equal marginal probabilities of presence do not suffice. For example, start with a fair presence bit and copy the previous bit with probability $3/4$, flipping it otherwise. Every marginal is fair, yet given the first pocket the size mass is $(1/4)(3/4)^{B-1}$. For the geometric law $\kappa=-\log p$. More generally the same size calculation applies when $-\sum_{j<B}\log p_j-\log(1-p_B)=\kappa B+o(B)$, precisely \eqref{eq:fabric} at exponent one for this size factor. The first contact, blank machinery, energy at startup, probability of a wet primer and failed attempts belong to the founding calculation. Build and support large stores at their real prices. Assume a fixed cost per pocket and either parallel supply or the required waiting time before the age clock starts. Beyond the specified entry law, assume no additional risk of loss that grows with $B$. The physical time per operation is the same for all $B$. Such an ideal store can use a collective pressure or height with hard saturation and fixed withdrawal and delivery ports. No search over the compartments is needed.

A finite version stops at a maximum size $M$ and rejects oversize preparations. Its support, materials, power and preparation time are finite. The estimates below only need $M/b_n$ bounded below by a number strictly greater than one, with $b_n$ the selected size. This follows by the same upper bound and the single-size lower bound. An uncapped geometric construction has finite mean work under any polynomial charge. Each individual entrant still has finite storage.

\begin{thm}[Formation penalty at the change of prevalence]\label{loc:core-occupancy-762}\label{d:rS41}\label{d:th:age}
Let $R>b>0$. Use either a single irreducible hard experiment of Theorem~\ref{th:inherit} with a positive current of actual renewal and filled entry as in Theorem~\ref{th:mix}, or the full operative experiment of Theorem~\ref{d:th:fullsize} starting from its wet primer. In the first case set $k=1$. In the second use its actual $k$. Assume the per-step law, pattern and commissioning bounds are uniform as $T_0$ varies. Count renewable histories with at least a sufficiently small fixed positive rate of actual renewed changes. One may require reuse on the inlet of Theorem~\ref{d:th:fullsize} and a further fixed number of paid changes on that apparatus. In the hard case, the probability of a further task must have a uniform positive lower bound on the counted endpoints or on the fixed-margin subevent of \eqref{d:eq:marknew}. Let $Z_R,Z_P$ be the two joint masses of entry and the required history through age $n$, including the chosen endpoint test. Define $a=\log(R/b)$, and $c=3(\kappa^2\chi/4)^{1/3}$. Then
\begin{align}
 \log(Z_R/Z_P)&=an-T_0+(k-1)\log n-c n^{1/3}+o(n^{1/3})
     &&\text{at fluctuating balance},\label{d:eq:crossovercrit}\\
 \log(Z_R/Z_P)&=an-T_0+(k-1-\kappa/\alpha)\log n+o(\log n)
     &&\text{in case (iv)}.\label{d:eq:crossoversurp}
\end{align}
Case (iv) of Theorem~\ref{th:inherit} is strict surplus with depletion risk. At balance, for $n=T_0/a+z T_0^{1/3}+O(1)$ as $T_0\to\infty$, the ratio tends to zero for $z<c/a^{4/3}$ and to infinity above that threshold. In surplus, use $n=T_0/a+z\log T_0+O(1)$ and the dividing value $(\kappa/\alpha-k+1)/a$. These are age-band limits. At equality, finer information is needed. At balance the $(k-1)\log n$ term comes from extracting a polynomial factor and is smaller than the stated error scale.

Within the two classes the age-specific share is $Z_R/(Z_R+Z_P)$. The same log ratios apply at a shared regenerative site with common independent erosion survival $\xi>0$ per period and the same two founding outcomes, conditional on age. Other layouts can be included by summing their own masses. This does not imply majority over all ages or all possible devices.
\end{thm}
\begin{proof}\label{loc:core-occupancy-774}
Multiply the actual entry mass by the actual conditional history mass before summing over sizes. In the first case the positive-current estimate \eqref{d:eq:marknew} removes an exponentially small term. In the second, the paid comparison \eqref{d:eq:miss} and the ordered production and reuse proof give the same leading terms after extracting $(1+n)^{k-1}$. On an independent inlet the matching no-miss lower histories suffice. On paths where the endpoint probability has a uniform positive lower bound, imposing the endpoint requirement costs only a bounded factor. If those paths reserve a fixed margin $h$ on inherited ports, apply the lower estimate at $B-h$ and repeat the prefix test on replaceable ports as in \eqref{d:eq:marknew}. Writing $B'=B-h$ gives $-\log\pi_{B'+h}=\kappa B'+o(B')$, so the lower mixture has the same leading price as the unrestricted upper estimate. At $\gamma=1$, the critical size formula gives
\[
 (3/2)\kappa(2\chi n/\kappa)^{1/3}=c n^{1/3}.
\]
In surplus the size formula gives $\kappa\log n/\alpha$. Subtract the log passive mass, including its initial $a_P$. Substitution of the two age sequences gives the two signs after division by $T_0^{1/3}$ or $\log T_0$. Each fixed preparation multiplier costs $O(1)$ in the logarithm. At a shared site of given age both terms have the same erosion power and mean cycle denominator by Theorem~\ref{d:th:pop}. They cancel. If erosion also acts during the further test, include it in that test's probability as above. A resource gate allocating different founding opportunities must be counted before cancellation.
\end{proof}

For the complete independent-inlet learner, $\chi=\pi^2d(1-d)/4$ at balance and $\alpha=\log((1-d)q/[d(1-q)])$ above it. For the bearing, $k=1$ with its own local $b,v$. For a hard pair of critical opposite lines, $\chi$ is four times the single-line value at the same marginal variance. Hence both the selected size and the delay beyond the naive crossover are multiplied by $4^{1/3}$ if other quantities are fixed. These ratios need no separate fit to each population. When net use has a positive mean, the unrestricted factor cannot be used in these formulas. At a specified finite stock, use the restricted roots. Under a different size tail use the actual sums, since an arbitrarily large paid start can sometimes mask a permanent deficit over a finite horizon.

\Needspace{10\baselineskip}

\subsubsection{A joint prediction starting before any device forms}\label{d:sec:jointnew}
Use Corollary~\ref{cor:formedcurrent} with fixed capacity first. Let $G_*$ be the largest log factor attainable at the prescribed current with unlimited storage. For the finitely many classes tied at $G_*$, compare the sums of the scaled entry price $d_i^{\,0}$ and the post-entry current coefficient $C_i$. A more expensive entry into a better class need not lose at long ages.

For instance, set the deposition intensities $x,y,z_c$ of \eqref{d:eq:entryexp} to fixed positive prefactors times $\exp(-\tau_x n/B^2)$, $\exp(-\tau_y n/B^2)$ and $\exp(-\tau_z n/B^2)$, respectively. For the two-position learner with a specified initially working circuit pattern of $j$ required occupied control positions, $d_i^{\,0}=2\tau_x+d\tau_y+j\tau_z$, with $d$ here the trench length. This uses a distinct supply for the passive pockets, priced at each $B$ but independent of $n$. For a closed irreducible powered block as in Section~\ref{d:sec:twocurr}, the turn coefficient $C_i$ is given in Corollary~\ref{cor:twocurr}, where $d$ instead denotes the opportunity fraction under continuing operation. For the bearing, with common contact dose $\tau_x$ and a chain of $d$ links, $d_i^{\,0}=(d+2)\tau_x$ for the connected class with recess. Both calculations follow from occupied-site counts and the funded lower paths. If an indispensable contact has zero support, entry is impossible and the finite-price assumption fails.

The probabilities include the cost of the old support during learning. In particular the stronger row bounds in Theorem~\ref{d:th:paid} give $.995(.794)>.779$ and $.995(.928)>.501$ even after commissioning on working material, against the respective locked-detent fair ceilings. Conditional on a reversal the locked ceilings are at most $.737+.001$ and $.05+.001$. These bounds apply to funded calls. The inlet and the founding law must still be applied to unchosen regions. If $N$ independent regions have $\log N/n=-G_*+\nu/B^2+o_n(1)$ at each $B$, Corollary~\ref{cor:formedcurrent} gives an appearance threshold at $\nu=\min_{i:G_i=G_*}(d_i^{\,0}+C_i)$ in the indicated ordered limits. Indeed the lower time limits have the same leading coefficient by the single-reserve theorem in Section~\ref{sec:robin}. With a strict gap, choose a sufficiently large fixed $B$ and a sufficiently small tolerance, then take $n$ large and bound the probability between $1-e^{-NZ}$ and $\min(1,NZ)$. This is a joint prediction from deposition, service and actual production under finite expenditures at each setting. A limit with fixed stock, a size drawn once from a tail, and this sequence of independently chosen doses are three different physical experiments.

\Needspace{11\baselineskip}

\section{What a physical intervention can identify}\label{d:block:20}
The comparisons above depend on what the experimenter can interrupt or replace. Two mechanisms can give the same service record but respond differently to an intervention. There is also a limit to this test. The effect of using a prediction can be positive yet arbitrarily small. We examine what this implies for attempts to infer experience from physical regulation.

\subsection{Prospective regulation and the interpretation of experience}
\label{d:V:sec:psy}

Consider a psychophysical premise that supplements the physical account of CR. Suppose an individual has experience if and only if its ongoing, temporally integrated model of mutually exclusive continuations causally influences how that same material individual regulates its own continuation. Suppose also that phenomenal organisation varies continuously with the strength of that causal influence. These are hypotheses about experience. The following argument tests their consistency and identifies what the physical observations can establish on their own.
One can ask the same consistency question for a broader premise involving regulation of any activity. The logical argument below works for either choice once its causal test is fixed. Evidence of an effect on an unrelated activity need not pass the narrower test.

Let $M$ denote the internal state used to predict possible continuations. For each pair $(m,m')$ in the allowed intervention set $\mathcal I_M$, vary only $M$, holding sensory access, action options, initial work and the incumbent maintenance route fixed. Let $R_{0:H}$ record the resulting regulation of the same individual through horizon $H$. We measure the strength $\Gamma_H$ of the causal effect by taking the supremum of the total variation distances between the paired laws of that record,
\begin{equation}\label{d:vtag:36}
\Gamma_H=
\sup_{(m,m')\in\mathcal I_M}
\left\|
\mathcal L(R_{0:H}\mid\operatorname{do}(M=m))
-\mathcal L(R_{0:H}\mid\operatorname{do}(M=m'))
\right\|_{\rm TV}.
\end{equation}
The intervention must preserve these physical conditions and change more than the displayed label of the model. If no intervention meets these conditions, $\Gamma_H$ is undefined and the experiment gives no estimate of the coupling.

\begin{prop}[Why vanishing causal influence leaves experience undetermined]\label{loc:core-occupancy-818}\label{d:rV70}
There are families of paid physical controllers for
which $\Gamma_H(\epsilon)=\epsilon\Gamma_H(1)$,
$0\le\epsilon\le1$, with $\Gamma_H(1)>0$.
Thus the nonnegative measure of physical organisation $I(\Gamma)=\Gamma$ can approach zero continuously, while the binary predicate
$\mathbf1_{\{\Gamma>0\}}$ changes at zero.
The continuity clause is consistent
with a graded organisation measure and binary
occurrence, but it does not determine whether
experience is graded, binary, or absent.
Moreover, the physical axioms and every theorem
in the model admit both an interpretation
with no assigned phenomenal state and one with
an independently postulated state
$E_{\rm ph}=I(\Gamma_H)$ wherever the intervention measure is defined. A third extension assigns
experience to a purely reactive individual with
no prospective model. Therefore neither
necessity nor sufficiency of prospective modelling
for experience follows from the physical axioms.
\end{prop}
\begin{proof}\label{loc:core-occupancy-840}
Use the press in Theorem~\ref{nog}. Let the required setting be the parity of the preceding signal and a present cue. The model scores both settings using the stored signal bit and selects the predicted match. Hold the job and cue fixed while reversing only the stored bit. The two issued settings then differ. The baseline uses the cue alone. Record the setting, transfer and cost, excluding the intervened register itself.

Supply four work packets and ticks for storage, the two evaluations and an independent gate, with dummy loads on the baseline branch. Pay the three further packets and ticks and one blank for the press on either branch. The gate selects the model for the entire record with probability $\epsilon$ and the baseline otherwise. Write $P_m,P_{m'}$ for the distinct model-dependent record laws and $P_0$ for the common baseline law.
The two intervened trace laws are
$(1-\epsilon)P_0+\epsilon P_m$ and
$(1-\epsilon)P_0+\epsilon P_{m'}$.
Their difference is $\epsilon(P_m-P_{m'})$,
so total variation, and the supremum in
\eqref{d:vtag:36} for this fixed intervention family,
scale exactly with $\epsilon$.
This uses a nonempty family and does not require the supremum to be attained. Here the issued setting alone separates the model-dependent records, so $\Gamma_H(1)=1$. The continuous measure and discontinuous indicator then have the stated limits.
Finally, the physical transition law does
not contain $E_{\rm ph}$. Assigning it no
phenomenal interpretation or adjoining
the displayed psychophysical identity
leaves every physical probability and
proof unchanged.

In the first interpretation, a
working model lacks experience, so the model need not suffice for experience.
In the third, append the same independent positive
phenomenal value to all histories, including those
of the direct controller with its model physically
removed. This rules out necessity while leaving
the generator unchanged. A physical theorem cannot
distinguish these interpretations without
an additional premise concerning experience.
\end{proof}

\bookpart{evidence}{Numerical evidence}
  {A test that starts with a working device cannot estimate the probability of building one from a blank site.}
  {The finite storage calculations require no sampling. The experiments compare the two physical systems from commissioning through repeated returns. The bearing provides a third test of the storage law. Each estimate specifies which starts enter its denominator. Section~\ref{d:details:conditions} shows how that choice affects the comparisons in Part~\ref{part:tables}.}

\section{Finite predictions and comparisons}\label{sec:checks}
The first calculation finds the largest stock deficit at which the system can still meet the reliability target for a sequence of future changes. For the fair probe described before Theorem~\ref{future}, we initialise the backward recursion with a column of ones and apply the finite tridiagonal matrix once for each of the $h_B$ future demands. At $B=1280$ and $h_B=327680$ the success probabilities at deficits $545$ and $546$ are $0.800051$ and $0.799449$. Thus $545$ is the last passing deficit for $\theta=0.8$. Table~\ref{tab:finite} gives scaled negative log factors or differences in those factors.

\begin{table}[!hbp]
\caption{Scaled log losses and differences in the finite models. Each part uses its own capacities. The last column is the limiting prediction.}\label{tab:finite}
\centering
\begin{tabular}{@{}lrrrrr@{}}
\hline
$B$ & 20& 80& 320& 1,280 & Limit\\
\hline
Quiet, Fig.~\ref{fig:clocks} &4.493 &5.928 &6.586 &6.768 &6.829\\
Inlet gap &7.100 &9.826 &10.761 &11.016 &11.103\\
Unequal widths &5.207 &6.302 &6.638 &6.726 &6.756\\
\hline
$B$ & 16& 32& 64& 256& Limit\\
\hline
Triangle, free &1.952&2.186&2.320&2.429&2.467\\
Triangle, fixed &8.832&10.341&11.265&12.053&12.337\\
\hline
\end{tabular}
\end{table}
The inlet gap uses $\alpha=1/2$. For unequal widths $(1,1/2)$, we use $J_-$ and the same two independent fair uses. We minimise the sum of the two log roots at opposite prices on $Y_1,Y_2$. Each tilted matrix is similar to a symmetric tridiagonal matrix with off-diagonal entries $1/2$ and a single holding weight $e^{\mp z/B}/2$. At the minimising price, the centred mean vanishes, giving the finite flow optimum. The comparison thus includes an interior price as well as the two extremes. For the triangle, we construct the transition matrix separately for each capacity. We solve both eigenproblems through $B=64$ and check the positive-vector equations through $B=256$ (33,153 states, maximum absolute residual below $10^{-15}$ there). The ratio at that size is $4.96168$. Weighting each lattice state by the square of its free eigenvector and multiplying each axis probability by $B$ gives $2.97667$ for both faces at $B=256$ versus the limiting $3$. Iterating the unpriced survival kernel from a vector of ones also checks the midpoint weights through $B=64$.

With $\ell=1$ and $\alpha=0.4$ in Theorem~\ref{leak}, the eigenproblem of Corollary~\ref{airy} gives coefficients about $23.4282$, $94.3061$ and $378.319$ at $\delta=0.60,0.50,0.45$. The last value times $0.05^2$ is about $0.94580$ versus the limiting $0.946803$. These are grid approximations to the continuum prediction. The discretisation uses piecewise linear stiffness, trapezoidal mass and the Robin endpoint term, with a scalar search over prices. The two finest grids of 1,024 and 2,048 intervals differ by about $0.0111$ in the last coefficient. The comparison indicates sensitivity to grid resolution. It provides neither a certified error bound nor a measurement on a discrete device with leakage.

\subsection{Comparison with simulated operations}
For an independent fair signed use $Y=\pm1$ per step, an actual change $J=1$ occurs with probability $(1+\rho Y)/2$ given the use. Otherwise $J=0$. The signed mark $2J-1$ has unit variance and correlation $\rho$ with $Y$. The target mean of $J$ is $1/2$. Production, opening and the change itself are separate operations. Each successful path retains its own stock.

The finite prediction uses the exponential weight on the centred count at a numerical approximation to the minimum of the finite log root. Denote the expected weighted survival mass at step $n$ by $M(n)$. We estimate the scaled loss from $B^2\log[M(n_0)/M(n_1)]/(n_1-n_0)$ for two ages $n_0<n_1$. This tests a generating function at a specified weight. We also compare direct count probabilities with a count recursion. At $\rho=1$ the weighted comparison uses survival between two absorbing walls from midstock. This event has the required exponential rate, although its finite-time probability differs from that of the count constraint imposed from full stock.

\begin{figure}[htbp]
\centering
\includegraphics[width=1\linewidth]{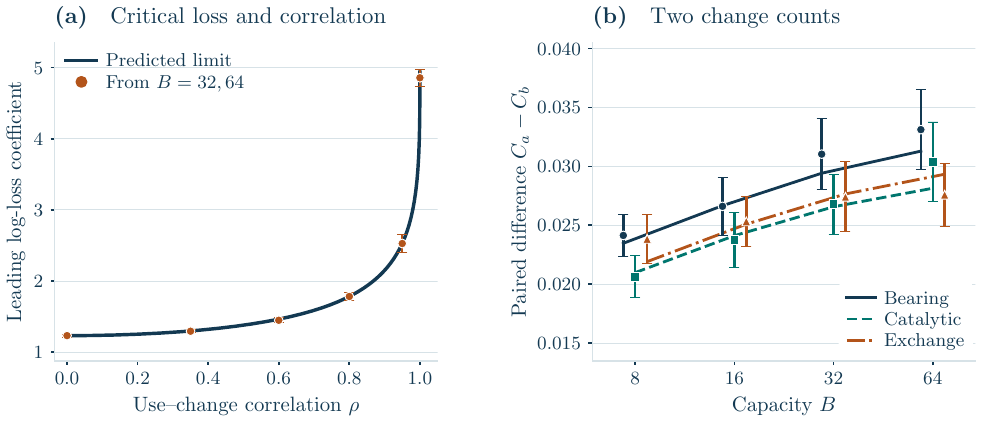}
\caption{In (a) the points extrapolate from capacities 32 and 64. The reference curve is $\mathcal K(\rho^2)/2$. In (b) the difference $C_a-C_b$ compares all completed changes with the subset accompanied by immediate replenishment, each at its own mean. Lines in (b) give finite predictions. Error bars extend two standard errors in each direction. Finite comparisons use the measurement windows. The continuous prediction uses the limiting covariance.}\label{fig:penalty}
\end{figure}

Figure~\ref{fig:penalty} compares the measurements with finite matrix powers and the prediction of Theorem~\ref{th:current}. Panel (b) uses the same physical histories for both marks. Sections~\ref{d:S:loss} and~\ref{d:S:transfer} give the models and their paired estimates. Panel (a) displays the extrapolation. In the underlying measurements at $B=64$ and $\rho=0$, the estimate from $262{,}144$ paths at ages $3380$ and $5915$ was $1.1796\pm0.0052$ against $1.1777$. At $\rho=1$ the corresponding values for $524{,}288$ paths at ages $2178$ and $4356$ were $4.6265\pm0.0267$ and $4.6420$. The uncertainties here denote one standard error calculated from 64 batches, with the two ages paired. Extrapolating linearly in $1/B$ from $32$ and $64$ gives an endpoint ratio $3.9344\pm0.0607$ against $3.9903$ from the same finite calculation. Its limit is four. These simulations concern the scalar specialisation. The two-store measurements in Section~\ref{num:triangles} use the physical transactions directly.

\subsection{The frequency of fresh changes in the first exchange period}
Across the four capacities in the multi-period exchange sample (X), 113,715 of 524,288 starts yielded a change with a fresh receipt in the first period. The predicted fraction was $.214774$ (post hoc comparison, pointwise $p=.000188$). In an independent sample of first decisions, 166,888 of 778,240 starts met the same condition ($p=.478079$). The confidence interval for this sample contains the prediction and excludes a persistent deviation as large as the excess in the multi-period sample under the stated test. Smaller systematic effects remain possible. Section~\ref{d:exchangecheck} gives the sampling laws and uncertainty calculations. 

\section{From a blank instrument to repeated operation}\label{d:S:protocol}
We compare three designs in the catalytic compartment (C) and the exchange pair (X). In the first design, calibration uses known fixture identities and checks some decisions against the latent sign. These trials measure the response to supplied information. In the reference and retained designs the controller must identify the contacts from observations it pays for. The reference design uses a common precision target. The retained design sets separate targets for initial sensitivity and policy calibration. Its prespecified reliability test covers four commissioning groups and eight conditional report groups. Section~\ref{num:fresh} describes separate experiments in which an independent observer scores each decision without influencing it.
\textbf{Commissioning} starts with a working physical system and blank learning records. The incumbent maintains service while the system pays for observations. The first operating challenge is fresh. A commissioned state has covered calibration tables, two independent validated records and the material and work capacity to run the decision.

\textbf{Survival} requires passing the compulsory deadline. In C the current tip must supply a new wall impulse and both repairs must finish. In X both individual maintenance debits must be payable after the actual routing lottery. Absorption sets all four margins to $-1$. A calibration timeout cannot produce a positive report. A failed or refused move can leave the incumbent alive.

\textbf{Transfer} in C distinguishes displacement from subsequent successful service under the new tip. \textbf{Matched funded return} additionally requires the correct active type and detent, the same material boundary, renewed apparatus, cleared slots, energy closure and two validated records. A reversal requires a certified correction. In X the transfer of work is lossy and there is no catalytic role to replace. X validates its new record before maintenance. C validates after service and renewed links. A survivor can miss the return criterion. These cohorts use a fixed supply schedule to classify returns. Varying the supply tests whether the system can fund the next turn.

\subsection{Estimates with known fixtures}
Program M uses a learned predictor. Program P pays for the same preliminary comparison and tests the proposed change on fresh material before deciding. A direct controller dispenses with the informative comparison. We match the physical opportunities and prices across comparisons. To demonstrate discovery, the controller must base its decision on observations it has paid for, without access to the latent sign.

Let $T=10^{27}$ be the half-period time allowance. The C and X periods last $2T+8$ and $2T+1$ model time units. Acquisition lasts $10^{200}$ units. A repair costs $K=10^{480}$ work packets. C has capacity $1000K-2$. In X, write $b_x=2K+2$ and $r_x=b_x+1$. The upper member can spend $2r_x$ to deliver $r_x$, after which each must pay $r_x$. The joint capacity is $10K+14$. At the central setting, the terminal event has rate ten over one unit of time with routing probability $1/(1+19^{-y})$ at signed setting $y$. In C the two repair races run for two units each against unit loss with rates $50+x$ and $4+\zeta y$ for coordinates $(x,y)$ and input sign $\zeta$. The two catalytic rates are 100 and .0004. A change still requires a successful stroke and both repairs.

Tables~\ref{d:tab:U196} and~\ref{d:tab:U27} specify the operating point for known fixtures and relate the recorded events to the underlying model. The sample sizes satisfy all 89 numerical conditions tested. Smaller samples may also suffice.

In Table~\ref{d:tab:U196} the requested internal error $e$ and domain allocation $\eta'$ determine the reach bound $\bar s$ and the per-attempt allowance $b_*$ in Section~\ref{d:S:calibration}. The repair rates use the local controls $x,y$ and sign $\zeta\in\{-1,1\}$. In the exchange row $y$ denotes the signed setting. The capacity row uses $B=b_x$ and $r=r_x$. The terminal rate is distinct from the loss rate $\mu(x)$. The separation $h_f$ is the calibration step. Times, rates and charges use the model clock and work packet.

\begin{table}[htbp]
\caption{Initial settings for acquisition and five funded returns.}\label{d:tab:U196}
\centering
\begin{tabular}{@{}>{\raggedright\arraybackslash}p{.219\linewidth}>{\raggedright\arraybackslash}p{.733\linewidth}@{}}
\hline
Choice & Value or constraint\\
\hline
Program set and horizon & Direct, predictor M, additional trials P. Five funded returns. Lifetime target 0.01, internal allocation 0.0005 per domain. Requested report error 0.00005, internal $10^{-7}$.\\
Confidence & $\bar s=1-e/256$, $b_*=\min(\eta'(1-\bar s)/4,e/32)$. Eight subshares and up to $10^6$ scalar cells. Test level $10^{-24}$, also below the finite AFM allocation.\\
Evidence & 16 binary raw maps on four symbols with history length one. 8,388,608 pairs per release, signed debit 1/256, half-normal scale 1, three grace ticks. Independent screen and fit each use 2,097,152 pairs. Validation has $1024^2$ observations.\\
Threat signals & Three permuted wires. Five billion passive frames per wire, first 200 million qualifying observations per value. Precursor-specific calibration reserves 32 frames per required sample.\\
Fresh route measurements & $10^{24}$ observations per perturbation, step $10^{-4}$, slope tolerance $10^{-5}$. Both columns remeasured at a new commitment.\\
Physical deadlines & $T=10^{27}$, C cycle $2T+8$, X cycle $2T+1$, acquisition $10^{200}$. Prefix hazard integral $10^{-9}$, evaluation loss integral $10^{-11}$. Port exposures 1 and $10^{-10}$ at rate 0.1625189295.\\
Catalytic rates & Repairs $50+x,4+\zeta y$ against unit loss for 2 units, constructor hazard $10^{-5}$. $k_H=100$, $k_L=0.0004$, dissipation $10^{-12}$, relaxation $10^{-14}$, slip rate 100. Unit loading, motion and service. Short forecast $10^{-6}$.\\
Exchange rates & $p_T=1/(1+19^{-y})$, event rate 10, unit final window, $\mu(x)=10^{-9}\exp(-x)/T$. Loaded totals agree in both modes.\\
Full calibration & $10^{166}$ attempts per forced arm, $h_f=10^{-27}$, slope tolerance $10^{-46}$, conditional mean width $10^{-76}$, transfer allowance $10^{-85}$.\\
Capacity & $K=10^{480}$, $W_C=1000K-2$, repair price $K$. $B=2K+2$, $r=B+1$, $W_X=10K+14$. Transfer costs the high member $2r$ and delivers $r$, then each member owes $r$.\\
Circuit and timing & 8192-bit controller words, $10^{60}$ bits reserved, $10^{40}$ bit operations per padded instruction envelope, $10^{-50}$ time per bit operation. $10^{69}$ common prefix price, plus $\sqrt K$ for P. Two commitments, one candidate, rollback, three shield nodes.\\
Preparation and change & At most 2,048 tip-copy attempts, rapid group exposure 10,000, controlled attachment window $10^{-4}$, fill intensity $10^{490}$, auxiliary loss and slow fuel $10^{-340}$. Positive switching rate selected last.\\
\hline
\end{tabular}
\end{table}

\begin{table}[htbp]
\caption{Physical equations governing the observations in a trial.}\label{d:tab:U27}
\centering
\begin{tabular}{@{}>{\raggedright\arraybackslash}p{.39\linewidth}>{\raggedright\arraybackslash}p{.55\linewidth}@{}}
\hline
Equations & Physical operation\\
\hline
\eqref{d:vtag:1}, \eqref{d:vtag:2}, \eqref{d:vtag:32af}, \eqref{d:vtag:37}--\eqref{d:vtag:39}, \eqref{d:vtag:49} & Reactions up to failure, unlabelled ports, work and material balances\\
\eqref{d:vtag:21c}, \eqref{d:vtag:26a}--\eqref{d:vtag:26d}, \eqref{d:vtag:32b}--\eqref{d:vtag:32f}, \eqref{d:vtag:32ak}, \eqref{d:vtag:32ao}, \eqref{d:vtag:40}--\eqref{d:vtag:47} & Paid paired signs, frozen validation, four forecasts, selective reopening, projected update and protection\\
\eqref{d:vtag:32s}--\eqref{d:vtag:32t}, \eqref{d:vtag:48}--\eqref{d:vtag:50} & Acquisition, contingent programs and ordered returns in the two systems\\
\eqref{d:vtag:51}--\eqref{d:vtag:58} & Geometry, deposition, growth, mechanics and service\\
\eqref{d:vtag:59} & Inhibited circuits, continuous wall identity and multiple transfers\\
\eqref{d:vtag:60}--\eqref{d:vtag:64} & Paid alternatives, matched interventions on threat, resources and readout\\
\hline
\end{tabular}
\end{table}

Commissioning begins with a sign comparison at each occupied port. Each commitment requires a separate screen, fit, fresh validation and slope probes. There are 18 possible frames, including a fixed delay. Failed attempts consume their own slots. Table~\ref{d:tab:U63} separates independent acquisition from reuse of a fitted table. Pooling 400 repetitions for each of the eight fitted tables gives a descriptive Wilson interval of $[.9988,1]$. For the eight independent successes, the exact two-sided 95\% interval is $[.6306,1]$.
With startup support loss bounded by $0.0001$ and statistical allocation $0.0005/4$, the analytical commissioning lower bound for these settings is $1-0.0001-0.51^{18}-0.0005/4$, about 99.977\%. The independent simulation sample is too small to verify even a 99.5\% success rate. The conditional replicates share estimates of the initial transfer law. Treating them as 3,200 independently learned tables would overstate the evidence.

\begin{table}[htbp]
\caption{Commissioning with known fixtures and blank records. Work is in packets and includes preparation, control and service during acquisition.}\label{d:tab:U63}
\centering
\begin{tabular}{@{}lrr@{}}
\hline
Measure&C&X\\
\hline
Independent starts & 8/8 & 8/8\\
Conditional repetitions & 3,200/3,200 & 3,200/3,200\\
Mean frames attempted & 1.625 & 2.375\\
Mean work & $8.57\times 10^{670}$ & $6.10\times 10^{671}$\\
\hline
\end{tabular}
\end{table}

Table~\ref{d:tab:U48} tracks the distinction between changing a setting and delivering service. Each row combines 2,500 starts at each installed sign. Each trial starts before the report. The initial setting matches the old mechanism. In this sample, the trials that completed service were precisely those that met the return criterion. The ablations below distinguish these outcomes. Intervals are pointwise 95\% Wilson intervals.

\begin{table}[htbp]
\caption{Service from a ready start with known fixtures. A displacement concerns C only. Admission records a fresh commitment. The final column gives the return percentage and its confidence interval.}\label{d:tab:U48}
\centering
\begin{tabular}{@{}lrrrrrr@{}}
\hline
Draw&Live&Updates&Moved&Served&Admitted&Return (\%)\\
\hline
C stay & 5,000 & 0 & 0 & 4,030 & 0 & 80.60\% [79.48, 81.67]\\
C reversal & 5,000 & 5,000 & 5,000 & 4,111 & 4,111 & 82.22\% [81.14, 83.25]\\
X stay & 5,000 & 0 & -- & 4,744 & 0 & 94.88\% [94.23, 95.46]\\
X reversal & 5,000 & 5,000 & -- & 4,767 & 5,000 & 95.34\% [94.72, 95.89]\\
\hline
\end{tabular}
\end{table}
The tip delivered a wall impulse in all 5,000 catalytic reversal trials. Subsequent repair failures account for the difference between movement and funded service. By starting sign ($+$ then $-$), C reversal successes were 2,054 and 2,057, and stays were 1,997 and 2,033. X reversals were 2,384 and 2,383, and stays were 2,375 and 2,369. Separate estimates for each sign have wider intervals. For example, the positive-sign C stay estimate alone cannot establish that the return probability exceeds 79\%.

In C, an impulse alone counts as delivery of pressure. Of the 5,000 reversal impulses, 889 were followed by failure. Conversely, X can validate a fresh claim before failing to meet its debits. This happened on 233 reversal trials. The 4,030 C stay returns in Table~\ref{d:tab:U48} give a pointwise Wilson interval excluding the leading stay prediction near .816972. This is one of many settings examined. Most pointwise intervals contain the corresponding predictions.

No M report was missed in the 10,000 primary trials per domain. The corresponding 95\% upper limit is about 0.0384\%, above the requested 0.005\% bound. Even with no missed reports, this sample is too small to establish the design tolerance. In 100 additional reversal blocks per domain, a deliberately induced late instrument fault interrupted the comparison. The comparison includes all elapsed time and costs. Neither domain recorded a release. No C trial survived, and eight X trials survived.

\begin{figure}[htbp]
\centering
\includegraphics[width=1\linewidth]{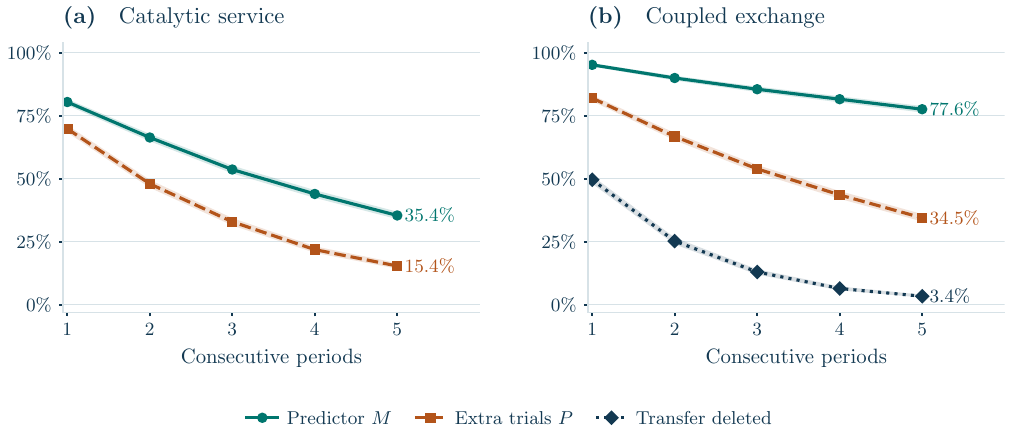}
\caption{Frequencies of consecutive funded returns with known fixtures. The additional physical test in P reduces the number of paths reaching the next decision. Intervals are pointwise.}\label{d:fig:original_ordered}
\end{figure}

Table~\ref{d:tab:U78} and Figure~\ref{d:fig:original_ordered} follow each of 4,000 initial assignments per program for five independent fair draws or until the first failed return. An individual carries its two records, physical state, work and remaining error allowances across periods. The fractions at ages five and one therefore have the same denominator. This matters when comparing M with P because each new material test adds exposure.

\begin{table}[htbp]
\caption{Consecutive returns with known fixtures. The final column gives the percentage and its confidence interval.}\label{d:tab:U78}
\centering
\begin{tabular}{@{}lrrrrrr@{}}
\hline
Program&1&2&3&4&5&Five (\%)\\
\hline
C M & 3,217 & 2,654 & 2,146 & 1,758 & 1,417 & 35.43\% [33.96, 36.92]\\
C P & 2,793 & 1,919 & 1,317 & 875 & 615 & 15.38\% [14.29, 16.53]\\
X M & 3,807 & 3,598 & 3,420 & 3,262 & 3,103 & 77.58\% [76.26, 78.84]\\
X P & 3,279 & 2,670 & 2,156 & 1,743 & 1,379 & 34.48\% [33.02, 35.96]\\
X no transfer & 1,984 & 1,010 & 520 & 258 & 135 & 3.38\% [2.86, 3.98]\\
\hline
\end{tabular}
\end{table}

The predicted five-period lower bounds for M are $.79^5$ and $.91^5$, about $30.77\%$ and $62.40\%$. In C, 39 M and 22 P entrants completed all five periods without a change of detent. In X the counts were 105 and 38. The X counts with no paid transfer were 106 and 38. Thus neither a run of returns nor an orientation history by itself measures the use of the transfer line. The isolated ideal observer with free prediction also achieved 135/4,000 on the same passive inputs. Its comparison ceiling is $.5^5=3.125\%$, inside the interval. Work left at the end of one X period was exported before the next load. The member with the lower stock cannot cover the deficit when the input requires a transfer.

The nominal within-frame switching rate is $10^{-10^{220}}$ per clock unit. Over exposure at most $10^{200}$, even division by a no-switch likelihood of $10^{-10^{205}}$ leaves a negligible correction. No spontaneous within-period switch was observed. Table~\ref{d:tab:U96} compares two joint settings inside the design range. In order, the six parameters are the integrated prefix hazard $\mu T$, the low catalytic rate $k_L$, the constructor hazard $d_C$, the high catalytic rate $k_H$, the slip rate $k_{\rm slip}$ and the additional port hazard rate $h_{\rm port}$. The vectors are
\[
\begin{aligned}
 1 &\quad (8.5\times10^{-10},\ 0.00036,\ 0.00002,\ 85,\ 75,\ 0.171),\\
 2 &\quad (1.4\times10^{-9},\ 0.00044,\ 0.000005,\ 125,\ 125,\ 0.153).
\end{aligned}
\]
Each cell pools 800 starts per installed sign. These comparisons do not isolate the effect of any one rate.

\begin{table}[htbp]
\caption{Funded returns per 1,600 assignments at each joint setting with known fixtures.}\label{d:tab:U96}
\centering
\begin{tabular}{@{}lrrrr@{}}
\hline
Joint setting&C stay&C reversal&X stay&X reversal\\
\hline
1 & 1,348 & 1,289 & 1,513 & 1,522\\
2 & 1,314 & 1,315 & 1,524 & 1,530\\
\hline
\end{tabular}
\end{table}
In a separate test outside that range, one hidden change was forced between pairs at 10\%, 50\% or 90\% of the block. Each position used 500 starts. In order of switch position, 410, 187 and 207 starts survived in C, and 25, 249 and 474 in X. Matched returns scored against the original draw were 0, 0 and 0 in C, and 0, 242 and 262 in X. After loading, only later X test inputs follow the changed stream. The original packets remain in place. An early reversal can give strong evidence about the wrong load. A separate Poisson check used 50,000 periods each at means 0.2, 1 and 2 to verify stream parity and fixed loads. These diagnostics do not estimate the primary rare-jump probability.

For a Poisson count of mean $m$, evaluating the generating function at $-1$ gives disagreement probability $(1-e^{-2m})/2$. We observed 8,142, 21,621 and 24,766 disagreements, respectively. Each observed fraction differed from its prediction by at most .017. At mean two, the prediction nevertheless falls below the observed pointwise 95\% Wilson interval.

\subsection{Effects of disabling individual mechanisms}
\begin{figure}[htbp]
\centering
\includegraphics[width=1\linewidth]{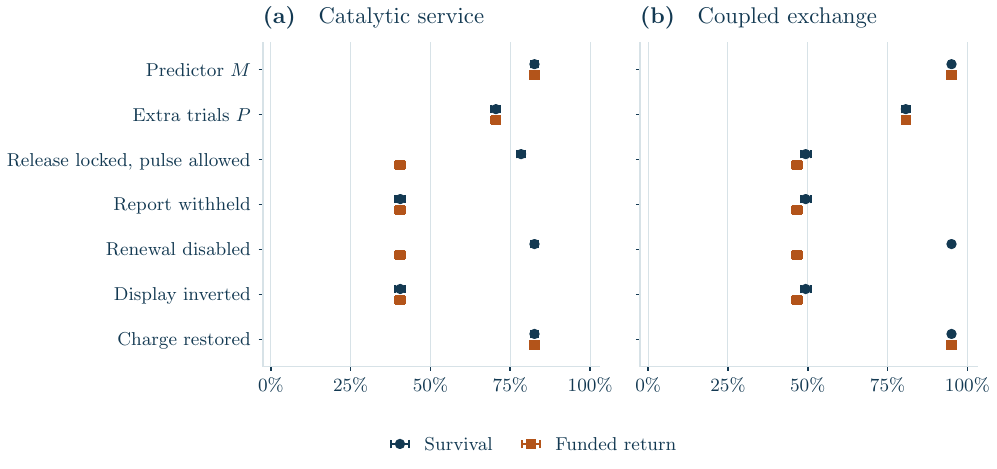}
\caption{Paired interventions with known fixtures. In the arm labelled ``Release locked, pulse allowed'', the catalytic pulse remains available even when the update is blocked. Disconnection can leave a survivor without the means to make a further change. Both outcomes refer to the full group assigned to the intervention.}\label{d:fig:original_interventions}
\end{figure}

Table~\ref{d:tab:U107} and Figure~\ref{d:fig:original_interventions} compare 4,000 fresh fair inputs per arm, with common terminal randomness and initial budgets. Reversal subsets contain 2,037 C and 2,032 X trials. In C, locking release blocks the controller update but still permits a pulse to promote the second tip. This leaves 3,135 survivors. Blocking promotion itself leaves 1,622. Both arms give 1,622 funded returns. Removing the means to renew the apparatus leaves initial survival intact while preventing funded return on a reversal. Table~\ref{num:controllers} separates the outcomes by draw, so a change in survival can be distinguished from a loss of readiness among survivors.

\begin{table}[htbp]
\caption{Paired interventions with known fixtures. A dash denotes an inapplicable intervention.}\label{d:tab:U107}
\centering
\begin{tabular}{@{}lrrrr@{}}
\hline
Intervention&C alive&C return&X alive&X return\\
\hline
Predictor M & 3,303 & 3,303 & 3,801 & 3,801\\
Additional tests P & 2,820 & 2,820 & 3,228 & 3,228\\
Same rule by table lookup & 3,303 & 3,303 & 3,801 & 3,801\\
Direct action & 1,622 & 1,622 & 1,974 & 1,861\\
Report withheld at full price & 1,622 & 1,622 & 1,974 & 1,861\\
Release locked, pulse allowed & 3,135 & 1,622 & 1,974 & 1,861\\
Renewal disabled & 3,303 & 1,622 & 3,801 & 1,861\\
Promotion blocked & 1,622 & 1,622 & -- & --\\
Display inverted & 1,621 & 1,621 & 1,974 & 1,861\\
Display selects P & 2,820 & 2,820 & 3,228 & 3,228\\
Shunt or cut, each & 1,622 & 0 & 1,974 & 0\\
Shunt and recharge & 3,303 & 3,303 & 3,801 & 3,801\\
\hline
\end{tabular}
\end{table}

Compared with locking release, M yielded 168 additional survivors in C and 1,827 in X. In neither paired comparison did a trial survive with release locked and fail under M. The equal-information transducer reproduces the same selector, update and physical commands. We verified agreement on each path. This comparison checks the consequences of matching information and prices. It cannot distinguish two descriptions of the same decision process.
M and P both retain the paid release block and the C spare. P additionally runs 8,192 fresh pairs including the full service comparison. At the central setting the independent probability of surviving the loaded port is 0.85. M pays for the predictor read with a much shorter port exposure. In the matched samples with known fixtures, P lost 584 live decisions in C and 612 in X. The comparison includes all these losses. The trial veto did not overturn a live positive alarm in these samples. The observed survival gain depends strongly on the declared extra hazard.

The calibrated fair pre-evaluation values for direct, M and P were respectively 0.408633, 0.816972 and 0.694426 in C and 0.499977, 0.949957 and 0.807463 in X. In the matched sample, M yielded 483 more survivors than P in C and 573 more in X. Under the specified port hazard and the conservative commissioning bound, the survival comparison favours M from the first attempt in each interface. The cold-start sample by itself cannot certify that bound.

Table~\ref{d:tab:U132} distinguishes the observed price of the extra block from a worst-case budget. The ranges use a bounded-variable Hoeffding interval for the mean additional cost of 4,000 blocks per domain conditional on the observed mean acquisition debit. The last row is a work calculation only. The error allocation for known fixtures covered five returns.

\begin{table}[htbp]
\caption{Work costs with known fixtures. The ratio is acquisition work divided by the difference between the measured cost of the extra block and the predictor cost.}\label{d:tab:U132}
\centering
\begin{tabular}{@{}lrr@{}}
\hline
Quantity&C&X\\
\hline
Mean extra packets for P & $1.460\times 10^{484}$ & $5.721\times 10^{484}$\\
Ratio in completed attempts & $5.87\times 10^{186}$ & $1.07\times 10^{187}$\\
Conditional 95\% range & $[5.60,6.16]\times 10^{186}$ & $[1.03,1.11]\times 10^{187}$\\
Worst-case count, rounded & $10^{439}$ & $10^{437}$\\
\hline
\end{tabular}
\end{table}

Table~\ref{d:tab:U145} isolates the effect of a second stored record. Compatibility is the fraction of the squared step length that remains after projection onto the directions preserving the registered responses. A threat triggered release operations only when both records were present.
One of the three permuted wires carried the value 1 with probability 0.9. The conditional probability of a change was 0.35 when the value was 1 and 0.005 when it was 0. Two independent fair wires accompanied it. The largest paid contrasts in the initial calibration tables were 0.02887 in C and 0.31055 in X. The other absolute contrasts were below 0.0001. Complementing both decoys on the same recorded inputs left every allocation unchanged. At the same initial work and damage, the common high-risk value caused immediate comparison by $T$. Quiet input kept the $2T$ routine timer and direct action at the intervening demand deadline.

\begin{table}[htbp]
\caption{Registry test with known fixtures. Entries give compatibility, the number $G$ of release operations and availability of scratch storage.}\label{d:tab:U145}
\centering
\begin{tabular}{@{}lrrrr@{}}
\hline
Input and registry&C&X&$G$&Scratch\\
\hline
Quiet, stable only & 0.99973 & $\approx$1 & 0 & Available\\
Quiet, both & 0 & 0 & 0 & Available\\
Threat, stable only & 0.99897 & $\approx$1 & 0 & Available\\
Threat, both & 0 & 0 & 41,943,047 & Displaced\\
\hline
\end{tabular}
\end{table}
Each cell used 1,000 starts per domain. The stable-only comparison paid for the same paired coupon with no registered route to erase. Full and sham commissioning costs were equal. Under high threat, 811 trials in C and 956 in X survived with either registry. $G$ includes five charged operations per pair, four setup operations and three grace ticks. This is a prediction about counted effort in the specified circuit.

Changing a display after measurement cannot create a signed release certificate. A severed bus blocks the write. A shunt removes the refresh slice of the paid control budget. Paid restoration replaces the actual missing packets. A separate one-packet check used 40,000 paired histories, damage rate 1, repair rate 2 and horizon 1. Without power, surviving the first damage clock has probability $e^{-1}$. A powered repair clock ringing first permits a second damage interval. Thus
\[
 e^{-1}+\int_0^1 e^{-s}(1-e^{-2s}) e^{-(1-s)}\,ds
 =e^{-1}\left(2-\frac{1-e^{-2}}2\right).
\]
There were 23,146 survivors with the circuit intact and the same number after restoration, compared with 14,772 under either shunting or disconnection. This tests the specified shared node only.

\subsection{Formation before commissioning}
The material experiment used 22,000 ensembles containing 48,012,800 regions across 55 combinations of size and dose. Each combination has 400 independent ensembles. There is one lane with one or two hard cells per region. The probability of two hard cells is 0.9, the conducting probability is 0.85, and the per-grain trapping probability is 0.85. At dose $x$ independent Poisson deposition gives a capture probability $q=1-\exp(-0.85x)$. Each region has at most one clamp per grain. All positions have the same adhesion, feed and wash laws. Regions unable to conduct at the wall contribute zero to the event counts.

The signs of the charge and three pulses were $+,+,-,+$. Seeds arrive at rate 1.05. Extensions and competing contacts have rate 2. Growth and spacer windows last $4(L+2)/2$. Body agreement has odds $L\exp(1.5)$ and the last position has mismatch probability 0.5. Word length takes values 5, 7, 9, 11 and 13 with $n=2^L$. Capture can destroy the incumbent directly. During a test the field stays off. Subsequent motion needs stored strain, after which a new impulse is still required. A new pair of bonds must grow from the surviving contact. The reserve, impulse and compulsory draw are 2, 10 and 5 in wall units. 

B records operating current, endogenous replacement and capacity to copy again. R requires two simultaneous contacts, an actual loaded test, movement to a different functional tip, successful service and renewed links. A stricter history begins with same-word renewal and completes two assessed changes. The counts cover the full assigned ensembles, including empty and failed regions.

In this population, the two occupants can descend from a common founder. For example, the rear occupant can be a sister of the incumbent. An unrelated rear occupant can meet R. The simulation omits further processing at ineligible ends, so the counts do not measure total expenditure across all regions. The experiment in Table~\ref{num:five} distinguishes current-pulse descent and charges the ineligible regions.

\begin{figure}[htbp]
\centering
\includegraphics[width=1\linewidth]{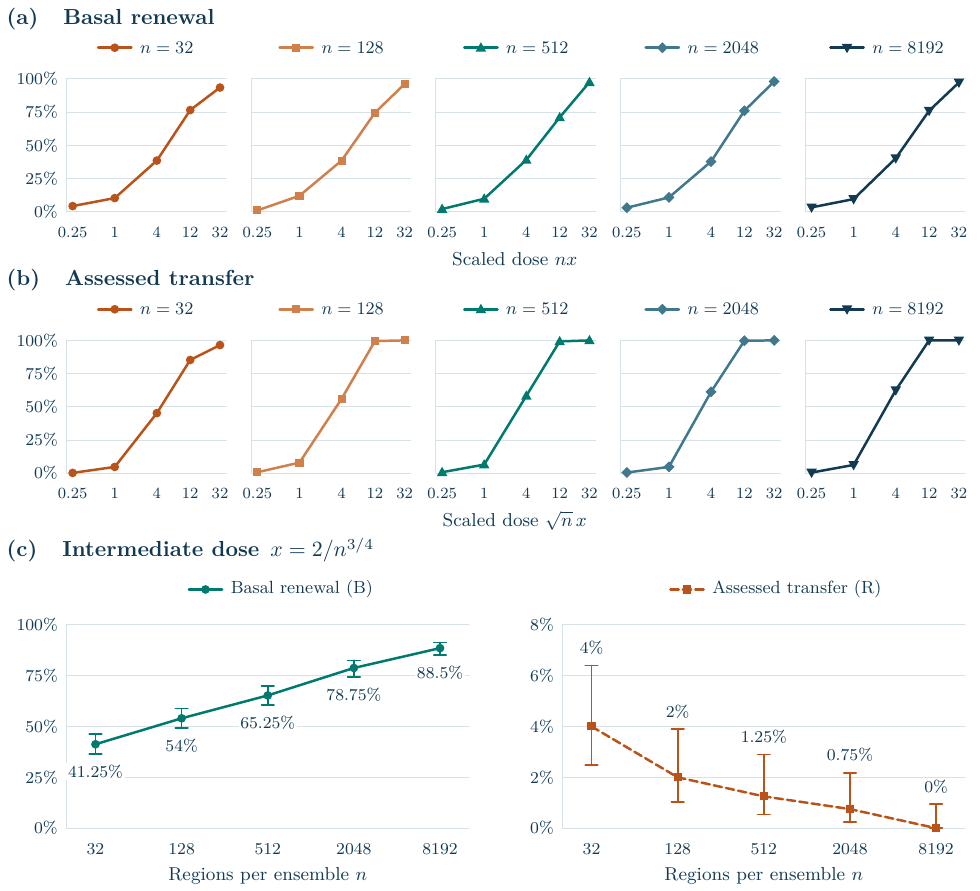}
\caption{Formation frequencies in 400 ensembles per dose and size. Each column in (a) and (b) fixes the number $n$ of regions per ensemble. The scaled dose is $nx$ for basal renewal (B) and $\sqrt{n}\,x$ for assessed transfer (R), which requires two contacts. At the intermediate dose $x=2/n^{3/4}$, panel (c) shows B and R on separate vertical scales. Error bars give pointwise 95\% Wilson intervals. Horizontal axes are logarithmic.}\label{d:fig:formation}
\end{figure}

Table~\ref{d:tab:U164} and Figure~\ref{d:fig:formation} compare doses for ensembles of $n=2^L$ regions. At $nx=4$, between 151 and 161 of the 400 ensembles achieved basal renewal at each size. At $\sqrt{n}\,x=4$, the number that achieved assessed transfer rose from 181 to 250 as $n$ increased from 32 to 8,192. The intermediate dose separates the two events. At the largest size, 354 of 400 ensembles achieved basal renewal and none achieved assessed transfer. The latter observation still allows a pointwise upper limit near $0.95\%$. These finite observations do not establish the asymptotic exponent. Table~\ref{num:formation} gives the counts and intervals for all three events at every dose, including the settings with no successes.

\begin{table}[htbp]
\caption{Number of ensembles with the indicated event among 400 at each dose. The final column uses $12/\sqrt n$ for the strict event.}\label{d:tab:U164}
\centering
\begin{tabular}{@{}lrrrrr@{}}
\hline
$n$&B, $4/n$&R, $4/\sqrt n$&B, $2/n^{3/4}$&R, $2/n^{3/4}$&Strict\\
\hline
32 & 154 & 181 & 165 & 16 & 11\\
128 & 154 & 224 & 216 & 8 & 19\\
512 & 156 & 233 & 261 & 5 & 29\\
2,048 & 151 & 245 & 315 & 3 & 28\\
8,192 & 161 & 250 & 354 & 0 & 36\\
\hline
\end{tabular}
\end{table}

In 60,000 paired opposite-tip trials, measured load--service covariance was .249825 versus .249800 predicted. If the two equiprobable tips have assessment means $A_H,A_L$ and forced service means $V_H,V_L$, assessment and forced service are drawn independently given the tip. Their covariance is $(A_H-A_L)(V_H-V_L)/4$. The gain is twice this covariance times the probability of movement before relaxation. There were 59,988 successes with assessment, 30,007 with the incumbent held and 29,973 with a shuffled drive preserving the marginal activation count. The measured gain was .499683 versus .499600 predicted. The relief condition prevented motion. In 10,000 deletion checks per arm, cutting the front or the seated successor eliminated wall pressure. Removing the extension contact left immediate service intact and stopped link renewal. The calculation did not use the rear flag in isolation, so these checks cannot identify the effect of deleting the rear reaction.

Table~\ref{d:tab:U184} follows a separate sample through both formation and learning. Every region in these ensembles received the same inhibited hardware before deposition. The tested lower event requires B, R, an intact positive tip, a clear rear site, pressure and restored links. A qualifying continuation must keep the same wall. Every eligible wall acquired a fresh table. Shared drive counts and common commissioning inputs were reused across regions within each ensemble. Blank or ineligible regions remained in the denominator and their hardware was budgeted. Table~\ref{num:joined} follows those ensembles from commissioning through five returns and accounts separately for the probability of the required signs.

The drive stratum uses $x=10/\sqrt n$ and the sequence $-,+,-,+,-$ from a positive terminal tip. A matched return at each step requires a handoff to the opposite sign. There were 30 ensembles per size. The last column multiplies the observed conditional fraction by $2^{-5}$. It estimates the contribution from this particular input string to the fair experiment. Other possible routes are excluded from this lower event.

\begin{table}[htbp]
\caption{Formation and learning in the same ensembles. The three columns following the eligible-wall count give the number of ensembles out of 30 with at least one successful wall. The final column gives the weighted percentage and its confidence interval.}\label{d:tab:U184}
\centering
\begin{tabular}{@{}lrrrrr@{}}
\hline
$n$&Walls&Ready&Two&Five&Weighted five (\%)\\
\hline
32 & 16 & 11 & 9 & 3 & 0.31\% [0.11, 0.80]\\
256 & 56 & 28 & 24 & 18 & 1.88\% [1.32, 2.36]\\
2,048 & 58 & 24 & 19 & 14 & 1.46\% [0.94, 2.00]\\
\hline
\end{tabular}
\end{table}

\section{Independent commissioning and conditional reports}\label{d:S:validation}
Both paid discovery designs start with blank learning records. The reference design uses the same sign strata and physical prices as the experiment with known fixtures. The controller pays for contact identification. During policy calibration, only copies that survive the holding period undergo the signed and additional comparisons. With known fixtures, the holding and port survival tests share a single draw, so measurements are charged even on paths that fail during the hold. The retained design allocates observations separately to initial sensitivity, policy calibration and each new admission. Table~\ref{d:tab:T108} shows why this saves work. Each calibration trial can require four large batches, whereas the stable row is measured only at initialisation. The stable slope in X can be as small as a few times $10^{-36}$.

\begin{table}[htbp]
\caption{Observation counts on each side of a perturbation. Steps and tolerances refer to the retained design. For both the stable row and policy calibration, the reference design uses step $10^{-27}$ and tolerance $10^{-46}$.}\label{d:tab:T108}
\centering
\begin{tabular}{@{}lrrrr@{}}
\hline
Measurement&Reference&Retained&Step&Tolerance\\
\hline
Initial stable row & $10^{166}$ & $10^{134}$ & $10^{-22}$ & $10^{-40}$\\
Policy calibration & $10^{166}$ & $10^{72}$ & $10^{-10}$ & $10^{-17}$\\
Fresh route admission & $10^{24}$ & $10^{24}$ & $10^{-4}$ & $10^{-5}$\\
\hline
\end{tabular}
\end{table}

The reliability test for the retained design covers twelve prespecified cells. The error allowance for each confidence bound was .00625 in the four acquisition cells and .003125 in the eight decision cells, giving a familywise level of .05. The acceptance criteria allowed at most four failures per acquisition cell and one per decision cell. Table~\ref{d:tab:T34} includes the individual in the negative X cell that died while performing the old function. Even the lowest confidence limit exceeds .995.

\begin{table}[htbp]
\caption{Readiness at the end of independent commissioning trials, with one-sided exact binomial lower bounds.}\label{d:tab:T34}
\centering
\begin{tabular}{@{}lrrr@{}}
\hline
Initial sign&Ready / assigned&Lower limit&Target\\
\hline
C positive & 2,500 / 2,500 & .99797199 & $>$ .995\\
C negative & 2,500 / 2,500 & .99797199 & $>$ .995\\
X positive & 2,500 / 2,500 & .99797199 & $>$ .995\\
X negative & 2,499 / 2,500 & .99713297 & $>$ .995\\
\hline
\end{tabular}
\end{table}

Each acquisition cell supplies its lowest-index covered state, fixed before the decision trials. Each of the four selected states faced a stay and a reversal using independent future draws. A wrong bit, a timeout, an interruption or failure to reach a decision alive counted as an error. A subsequent service failure left the recorded decision unchanged. Table~\ref{d:tab:T45} gives simultaneous bounds for these particular states. All eight upper limits are below .00005. The sample cannot resolve the smaller design error of $10^{-7}$ or establish uniformity over untested histories.

\begin{table}[htbp]
\caption{Forward errors by installed sign. Each stay or reversal column gives failures over assignments. The bound applies separately to each cell.}\label{d:tab:T45}
\centering
\begin{tabular}{@{}lrrr@{}}
\hline
Installed sign&Stay&Reversal&Upper limit\\
\hline
C positive & 0 / 160,000 & 0 / 160,000 & .00003605136\\
C negative & 0 / 160,000 & 0 / 160,000 & .00003605136\\
X positive & 0 / 160,000 & 0 / 160,000 & .00003605136\\
X negative & 0 / 160,000 & 0 / 160,000 & .00003605136\\
\hline
\end{tabular}
\end{table}

Let $f$ be the number of failures observed in $n$ assignments. Denote the cell error allowance by $\alpha_c$, the reciprocal of the null failure probability by $d$, and the forward bound at input $y$ by $U_y$. Section~\ref{d:S:calibration} derives the analytical commissioning bound $p_A$.
Under the prespecified law of independent trials, the one-sided upper bound $U$ on the failure probability is one if all assignments fail. For the observed counts $f<n$, it solves $\sum_{j=0}^f \binom nj U^j(1-U)^{n-j}=\alpha_c$. Inverting this monotone relation gives one-sided coverage. At the two null probabilities $1/d$, compare the tail numerator $\sum_{j=0}^f\binom nj(d-1)^{n-j}$ directly with $d^n\alpha_c$ by integer arithmetic at the largest passing count and the next count. The confidence limits use the equivalent beta quantile. The allowances for four blank-start tests and eight report tests sum to .05. A union bound on the probabilities of failing these twelve tests at $1-p_A$ and $10^{-7}$ gives joint power at least .99767746. The selected table may depend on commissioning. Conditional on the selected state, the reports are sampled from fresh independent streams. For a fair prior, the error probability conditional on a live report $y$ is bounded by
\begin{equation}
 \frac{U_{1-y}}{1-U_y+U_{1-y}}.
\end{equation}
The numerator is bounded by the wrong branch's forward error and the correct live mass is at least $1-U_y$. No additional posterior binomial experiment or multiplicity claim is needed.

\subsection{Paired controls when the controller pays for discovery}
In the reference design, the controller identifies available contacts and pays even for incomplete reactions. In each domain, all eight independent acquisitions and all 3,200 conditional repetitions succeeded. Table~\ref{d:tab:T60} compares returns with known fixtures and with paid identification under the same parameter settings. The sign-specific decision test above uses a separate sample.

\begin{table}[htbp]
\caption{Returns per 5,000 ready starts, with pointwise Wilson intervals for the reference percentages.}\label{d:tab:T60}
\centering
\begin{tabular}{@{}lrrr@{}}
\hline
Draw&Known fixtures&Reference&Reference (\%)\\
\hline
C stay & 4,030 & 4,090 & 81.80\% [80.71, 82.84]\\
C reversal & 4,111 & 4,118 & 82.36\% [81.28, 83.39]\\
X stay & 4,744 & 4,735 & 94.70\% [94.04, 95.29]\\
X reversal & 4,767 & 4,758 & 95.16\% [94.53, 95.72]\\
\hline
\end{tabular}
\end{table}
Each row pools the two 2,500-trial sign strata of the reference comparison. The prespecified report tests for the two orientations remain separate. At all three parameter vectors, conservative analytical lower bounds on the probability of return exceed .79695 in C and .92995 in X. The observed minimum projected gain fraction in the ordinary reference comparison was .999970616 in C and rounded to 1 in X. In both systems the analytical bounds in Table~\ref{d:tab:D36} establish that the first gradient component is nonzero.

\begin{figure}[htbp]
\centering
\includegraphics[width=1\linewidth]{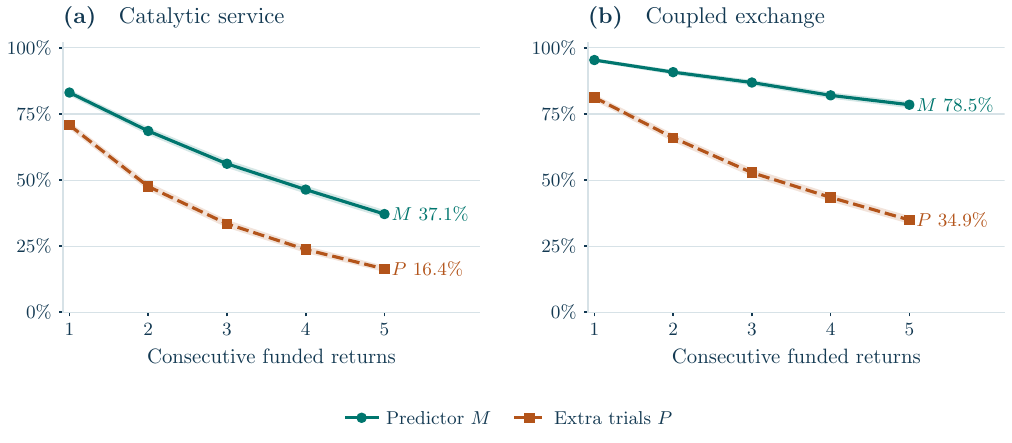}
\caption{Uninterrupted returns with reference sampling. The bands show pointwise Wilson intervals based on all assigned starts. For M in C the exact fraction at age five is $1{,}486/4{,}000=37.15\%$.}\label{d:fig:validated_ordered}

\end{figure}

Table~\ref{d:tab:T69} and Figure~\ref{d:fig:validated_ordered} show the five-demand comparison under reference sampling. All five counts for a program use the same 4,000 starts. Table~\ref{num:ordered} gives intervals for these nested events under both protocols, including the isolated members of X.

\begin{table}[htbp]
\caption{Reference counts of complete return sequences by length.}\label{d:tab:T69}
\centering
\begin{tabular}{@{}lrrrrr@{}}
\hline
Program&1&2&3&4&5\\
\hline
C M & 3,324 & 2,743 & 2,247 & 1,856 & 1,486\\
C P & 2,830 & 1,904 & 1,339 & 950 & 656\\
X M & 3,816 & 3,633 & 3,476 & 3,282 & 3,140\\
X P & 3,251 & 2,641 & 2,113 & 1,738 & 1,397\\
\hline
\end{tabular}
\end{table}

\begin{figure}[htbp]
\centering
\includegraphics[width=1\linewidth]{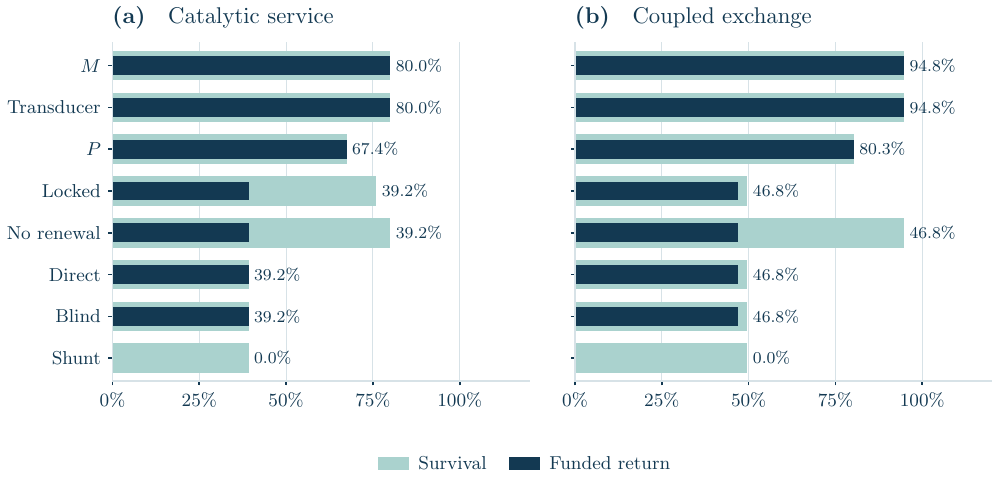}
\caption{Survival and funded return after one draw. Percentages denote funded returns. The transducer has exactly the information and transitions of M.}\label{d:fig:validated_interventions}
\end{figure}

Figure~\ref{d:fig:validated_interventions} gives the corresponding intervention comparison. Each arm uses 4,000 paired inputs. When renewal is disabled, an individual can survive a reversal even though no funded reversal succeeds.
In 4,000 matched attempts, M and P achieved 3,201 and 2,697 returns in C and 3,790 and 3,212 in X, respectively. Within pairs, M alone and P alone accounted for 504 and 0 returns in C and 578 and 0 in X, respectively. The retained cost cohort shares the paired seeds for future draws and gives identical counts. Each trial contributes once. P incurred 633 losses in C and 609 in X before the report. The additional test was performed at its stated cost. A negative sample can trigger a veto, although none occurred in these cohorts. The paired survival comparison includes the imposed exposure.

In the corresponding five-demand cohorts, 47 paths for M and 14 for P completed all five demands without a detent change in C. The corresponding counts in X were 103 and 52. In X, 112 completed paths for M and 42 for P involved no delivery.

Removing renewal left \textbf{1,633 C and 1,917 X survivors on reversals}, with zero funded reversals. On the matched draws with renewal, M restored every one of those survivors to readiness.
Blocking release still permitted physical promotion in C. Under this restriction there were 3,040 survivors but only 1,568 returns. The transducer matched M on every paired decision and outcome in both domains. These data do not distinguish M from an equally informed implementation of the same rule.
In the four precursor and registry comparisons per domain, only a full registry under threat incurred a positive conflict count. All 1,000 trials of this condition in each domain had $G=41,943,047$. Both sham cells and the full registry under the quiet condition had a count of zero. The uncommitted threat projection exceeded .9989.

In each domain, all 100 deliberately interrupted comparisons failed to complete the required reversal, and none authorised release. The diagnostic failure rates use separate denominators.
At joint settings 1 and 2 of Table~\ref{d:tab:U96} the reference design achieved the following numbers of funded stays and reversals, respectively. In C the counts were 1,311 and 1,304 at the first setting and 1,307 and 1,304 at the second. In X they were 1,501 and 1,522 at the first setting and 1,523 and 1,526 at the second. Each count is based on 1,600 trials. These comparisons are exploratory.

\subsection{Material identity and acquisition balances}
Table~\ref{d:tab:T93} follows the same 130 eligible walls through all three implementations. All walls came from a single material experiment. A successful transfer can change the material word while retaining the region and its boundary.

\begin{table}[htbp]
\caption{Counts out of 30 ensembles. Each triple gives the numbers with at least one ready wall, two returns and five returns, respectively. Size denotes word length.}\label{d:tab:T93}
\centering
\begin{tabular}{@{}lrrrr@{}}
\hline
Size&Walls&Known fixtures&Reference&Retained\\
\hline
5 & 16 & 11 / 9 / 3 & 11 / 7 / 5 & 11 / 8 / 3\\
8 & 56 & 28 / 24 / 18 & 28 / 23 / 17 & 28 / 24 / 13\\
11 & 58 & 24 / 19 / 14 & 24 / 20 / 15 & 24 / 20 / 15\\
\hline
\end{tabular}
\end{table}

For each of the 130 walls, imports equal debits plus exports exactly. We compute acquisition costs from the individual charges. With known fixtures, independent repair counts agree for every wall during both preparation and commissioning. The charges sum to all three work totals at each size.

The 130 walls with known fixtures reached 437 service calls. Both repairs finished in 351 calls, one finished in 70 and neither finished in 16. The 70 partial repairs still cost work. A failed assay gives the same binary result whether it ends before repair or after a paid repair. A work balance alone cannot identify which supports remain occupied after a failed copy. The service calculation with known fixtures records how many links grow but keeps only a completion flag for the pair. It cannot represent a single surviving link after incomplete regrowth. No such partial regrowth occurred in these 437 calls. The reference and retained designs keep the occupied count and replace only missing links.

Under the charging rule and count limits for known fixtures, the debit for $m$ walls and $r$ repairs is $K(36m+r)+s$. The other charges satisfy $0\le s<K$, so integer division by $K=10^{480}$ gives the repair count $r$ after subtraction of $36m$. The total does not identify the stage of each repair.

\subsection{Where work is spent}
\begin{figure}[htbp]
\centering
\includegraphics[width=1\linewidth]{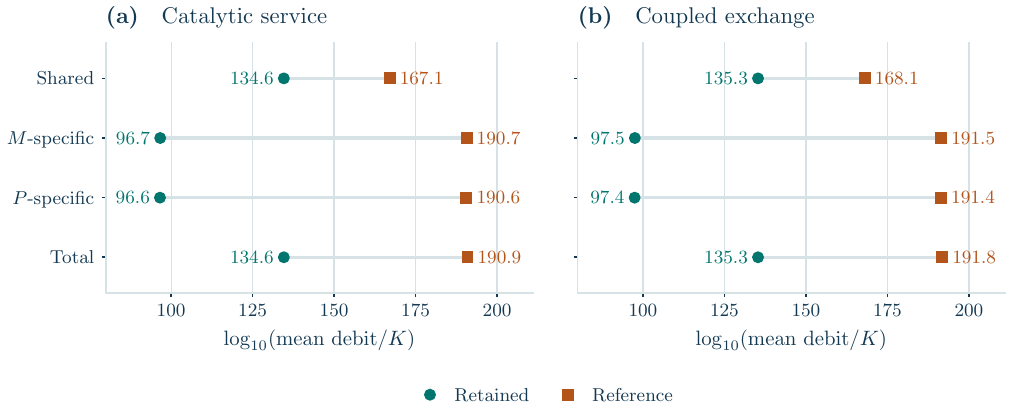}
\caption{Mean cost in units of $K$ on a logarithmic scale. The reference and retained designs differ in measurement counts. They use the same price per repair.}\label{d:fig:acquisition_cost}
\end{figure}

Table~\ref{d:tab:T120} compares mean acquisition debits with supply, which includes unused exports. For each domain, we average over all eight reference acquisitions and all 5,000 retained acquisitions, including the failed acquisition in the negative X group. Table~\ref{d:tab:T129} splits those same debits into common work and the extra work of each program. Figure~\ref{d:fig:acquisition_cost} shows that the common work accounts for most of the cost in the retained design. The estimated measurement counts fall by factors of $2.57\,10^{56}$ and $3.14\,10^{56}$ in C and X. Mean work falls by factors of $2.18\,10^{56}$ and $3.05\,10^{56}$, respectively. Even after these reductions, acquisition requires very large amounts of work in the model's units.

\begin{table}[htbp]
\caption{Acquisition per assigned start. Debits, supply and rounded sufficient ceilings are in multiples of $K$.}\label{d:tab:T120}
\centering
\begin{tabular}{@{}lrrrr@{}}
\hline
Design&Mean tests&Debit&Supply&Ceiling\\
\hline
C reference & $1.02816\,10^{191}$ & $8.56795\,10^{190}$ & $1.02816\,10^{194}$ & $10^{199}$\\
C retained & $4.00000\,10^{134}$ & $3.92157\,10^{134}$ & $4.00000\,10^{137}$ & $10^{140}$\\
X reference & $1.25800\,10^{191}$ & $6.10102\,10^{191}$ & $1.00640\,10^{192}$ & $10^{197}$\\
X retained & $4.00000\,10^{134}$ & $1.99991\,10^{135}$ & $4.00000\,10^{135}$ & $10^{138}$\\
\hline
\end{tabular}
\end{table}

\begin{table}[htbp]
\caption{Mean acquisition debit in units of $K$. Both alternatives are calibrated once in the common library.}\label{d:tab:T129}
\centering
\begin{tabular}{@{}lrrr@{}}
\hline
Design&Common&M only&P only\\
\hline
C reference & $1.15682\,10^{167}$ & $4.63132\,10^{190}$ & $3.93663\,10^{190}$\\
C retained & $3.92157\,10^{134}$ & $4.63132\,10^{96}$ & $3.93663\,10^{96}$\\
X reference & $1.14410\,10^{168}$ & $3.29785\,10^{191}$ & $2.80317\,10^{191}$\\
X retained & $1.99991\,10^{135}$ & $3.29785\,10^{97}$ & $2.80317\,10^{97}$\\
\hline
\end{tabular}
\end{table}

Table~\ref{d:tab:T144} separates the extra test from the total operating cost. A device that survives more often can pay for many more observations of its successor.
Every assigned P attempt incurred an activation cost of $10^{240}$ packets. A complete extra block contains 8,192 paired service tests. In each domain and design, all 4,000 assigned attempts completed the block. The completion count distinguishes a loss before the block from death at the loaded port afterwards. Separate controls forced each outcome. Since every assigned block in these samples was completed, the means per assigned and per completed block coincide. The pointwise 95\% bounded-variable intervals below concern P's \emph{additional} debit per assignment. These descriptive intervals are outside the family of reliability tests.

\begin{table}[htbp]
\caption{Operating work per assigned attempt in units of $K$. Brackets give pointwise 95\% bounded-variable intervals for the extra test.}\label{d:tab:T144}
\centering
\begin{tabular}{@{}lrrr@{}}
\hline
Plant&P extra [interval]&M total&P total\\
\hline
C & 14,602.839 [13,899.196, 15,306.482] & $1.36082\,10^{24}$ & $1.15332\,10^{24}$\\
X & 57,211.801 [55,100.872, 59,322.729] & $7.92444\,10^{24}$ & $6.66090\,10^{24}$\\
\hline
\end{tabular}
\end{table}
For each program, the mean operating cost is the sum of all focal and shadow debits incurred, divided by the 4,000 assigned attempts. Including the same acquisition cost for both programs gives the full cost of a single attempt. The observed excess cost of M remains $2.07498\,10^{23}K$ in C and $1.26354\,10^{24}K$ in X. For the five-return reference cohort, operating debits through termination per assigned entrant were $4.91246\,10^{24}K$ versus $3.19248\,10^{24}K$ in C and $4.18956\,10^{25}K$ versus $2.65567\,10^{25}K$ in X. These means include attempts that ended in death.

Table~\ref{d:tab:T155} considers the case in which P incurs no acquisition cost. It estimates how many completed attempts P would need for its additional activation costs to cover M's entire acquisition allowance. The ratio of observed means is descriptive. Only the retained allocation covers the stated sufficient horizons. Both estimates extrapolate far beyond the observed durations. Table~\ref{d:tab:T162} gives the principal resource commitments for that comparison.

\begin{table}[htbp]
\caption{Completed-attempt counts under separate budgets. The reference column is an arithmetic extrapolation.}\label{d:tab:T155}
\centering
\begin{tabular}{@{}lrrr@{}}
\hline
Plant&Reference&Retained sufficient&Mean-price ratio\\
\hline
C & about $10^{439}$ & about $10^{380}$ & $2.6855\,10^{130}$\\
X & about $10^{437}$ & about $10^{378}$ & $3.4956\,10^{130}$\\
\hline
\end{tabular}
\end{table}

\begin{table}[htbp]
\caption{Resources reserved before acquisition. Durations are in model time units. Arithmetic precision refers only to the host calculation.}\label{d:tab:T162}
\centering
\begin{tabular}{@{}lrr@{}}
\hline
Quantity&Reference&Retained\\
\hline
Maximum nested count & $\approx9.60\,10^{192}$ & $\approx7.20\,10^{135}$\\
Measurement cap & $10^{196}$ & $10^{137}$\\
Time before padding & $\approx3.84\,10^{197}$ & $\approx5.76\,10^{136}$\\
Charged duration & $10^{200}$ & $10^{200}$\\
Arithmetic precision & 1,280 bits & 1,024 bits\\
\hline
\end{tabular}
\end{table}
At the central setting the holding exponent is $10^{-9}$, the evaluation loss exponent is $10^{-11}$ and P's independent loaded-port survival is .85. M uses $10^{-10}$ of that exposure time at the same rate. The old-duty loss is .00002 and the background auxiliary loss rate is $10^{-340}$. The two designs use the same $K$, prices, hazards, elapsed time and power assumptions. The model requires enough stored work for jumps of order $K$ and a controller that consumes one packet per bit operation. Port rates are per active lane. These prices do not establish a conversion to watts or the feasibility of a hardware implementation.

\section{Error bounds and cost calculations}\label{d:S:calibration}

The measurements above apply to particular commissioned states. The analytical bounds cover both signs at all three specified parameter vectors, conditional on joint coverage of the table and evidence, restored supplies and a functioning apparatus. We first allocate the error probability over successive decisions, then propagate measurement errors to the decision margins and calculate the required work.
\subsection{Exposure and confidence budgets}
The experiment fixes the geometry, observation limits, prices and alternatives and calls for five returns. An attempt starts at a covered ready boundary. One failed return terminates the counted path. There is no unpaid restart. The bounds must cover both orientations, both fresh input values and every trace reached in a ready state. The internal error target is $e=10^{-7}$ and the requested forward error is $5\times10^{-5}$. Allocate $\eta'=0.0005$ to each domain. With $\bar s=1-e/256$ bounding the probability of reaching the next attempt, the allowance $b_*$ per reached attempt and the resulting two-domain bound are
\begin{equation}
 b_*=\min(\eta'(1-\bar s)/4,e/32)=4.8828125\times10^{-14},\quad
 2[\eta'/4+b_* /(1-\bar s)]=0.0005<0.01 .
\end{equation}

The two terms account for initialisation and the geometric sum of errors over attempts that the system reaches. The holding loss alone bounds the probability of reaching the next attempt. To cover the separate fixed-horizon AFM requirement \citep{adaptAFM}, choose $r=5$ for the reference design and $r=10^{390}$ for the retained comparison before choosing counts. Use $\alpha=10^{-24}$ and $10^{-440}$ respectively. Even $8\cdot10^6\alpha$ per cycle is below both $b_*$ and $\eta'/(8r)$. This allows one million scalar addresses per family, including unsuccessful calls, with considerable slack. The statistical families comprise the causal screen, release, validation, fitting, monitored enclosures and their checks. Physical failure probabilities, including mortality, are part of the killed kernel. The fixed-horizon union accounts for statistical error in AFM. It gives no assurance that physical failure probabilities multiplied by $10^{390}$ are small. The physical budget weights each attempt by the probability of reaching it.

Here and below $\alpha$ is the per-address error allowance. Let $n$ denote the number of signed pairs and $m$ the number of extra pairs for P. A screen selects a binary map on four signals from 16 candidates. Both designs require a signed comparison, fitting on a separate sample and validation on previously unused observations.
The bounded-pair width is $c(n)=\sqrt{2\log(2Jn(n+1)/\alpha)/n}$, with $J=10^6$ unless the registered finite screen pool of 16 is used. For a centred paired observation in an interval of length two, the tilted variance bound gives a log moment-generating function no greater than $t^2/2$. The stated width follows by optimising the exponential bound and summing $1/[n(n+1)]$. For a single Bernoulli mean the exponent is $-2n\delta^2$. For a validation sample of size $m_v$ the fixed-count width is $\sqrt{\log(\pi^2m_v^2/(6\alpha))/(2m_v)}$.

The last formula sums one tail over all possible counts. At each of the fixed validation sizes used here, twice its single-tail allowance is $12\alpha/(\pi^2m_v^2)<\alpha$. A simultaneous two-sided guarantee over all counts would instead require an allowance for both tails. For any one observed symbol, eight of the sixteen maps agree on a given output. Choosing that output need not identify their actions on unused symbols.

Both systems estimate a fresh slope with $N_V=10^{24}$ observations per side and column, using $h_V=10^{-4}$ and $A_V=10^{-5}$. On a match, the second sensitivity exceeds .055 in C and .27 in X. In X, the interval for the first sensitivity may include zero. In the retained design $4c(N_V)<1.91\times10^{-10}<h_V A_V/2$. Truncation is at most $5\times10^{-7}<A_V/4$. The sample sizes for causal screening, fitting and validation are $2^{27},2^{21},2^{24}$. The corresponding reference counts are $2^{21},2^{21},2^{20}$. The retained screen and validation radii are below .00397 and .00559. The correct effect exceeds .080 and failure risk is below .168. The causal check deducts $1/256$ before accepting. A validation rejection requires a sampling error above .009. Because activation is immediate, no intervening evidence can accumulate. Fresh commissioning frames and successor fits use the same procedure.

For the separate release test with $n=2^{23}$ signed pairs, the sufficient threshold before integer rounding in the tighter design lies strictly between 2,780,407 and 2,780,408. Hence 2,780,408 whole pairs suffice. The threshold $1/24$ less $1/256$ exceeds $1/32$. The mixture e-process therefore passes the test on every complete positive response. The controller still evaluates the test in each case. The probability of error in the signed comparison is bounded by $2\exp[-n(.08-1/24)^2/2]$. P adds $m=8192$ pairs with gap above .75 and failure bounded by $\exp[-m(.75)^2/2]$. Unused slots count towards both elapsed time and the grace period.

To derive the count, set $\delta=1/16$ and let $Z$ have the standard half-normal distribution. On the band $\delta/4\le Z\le\delta/2$, a mean at least $\delta/2$ gives exponential growth at least $3\delta^2/32$ per pair after the quadratic charge. The sufficient count is the ceiling of
\[
 \frac{32}{3\delta^2}\left[\log(2/\alpha)-
 \log \PP\{\delta/4\le Z\le\delta/2\}\right].
\]
Integrating two consecutive truncations of the alternating exponential series over this interval gives upper and lower bounds on the probability of the band. The resulting continuous threshold for $\alpha=10^{-440}$ lies in $(2780407.25,2780407.26)$.
Let $\mathrm{screen}$, $\mathrm{fit}$ and $\mathrm{validation}$ denote the sample counts for causal screening, fitting and validation, respectively. The number of trials reserved for a fresh route record is $F_V=4N_V+2(\mathrm{screen}+\mathrm{fit})+\mathrm{validation}$. The combined requirement satisfies $8[F_V+2(n+m)]+20n+10^{10}<10^{27}=T$. X allocates $T$ time units before the report and $T+1$ afterwards. C reserves $2T+8$ units. With these durations fixed, set $\mu=(\mu T)/T$ with $\mu T$ in the registered range $[.85,1.4]10^{-9}$.

For the protected measurement in X, the hazard acts for both units of the short exposure. Its signed mean at setting $x$ is $2e^{-2\mu e^{-x}}(1-e^{-10})-1$. Thus its slope at zero is $4\mu e^{-2\mu}(1-e^{-10})>3.39\times10^{-36}$. The disconnected column has zero true slope. Both columns are still sampled. The stable measurement is needed once at initialisation, allowing for retries. It cannot replace fresh evidence for the route.
Let $N_S,h_S,A_S$ denote the count, step and tolerance for the stable measurement. Set the retained stable count to $10^{134}$, step $10^{-22}$ and tolerance $10^{-40}$. Then $4c(N_S)<2.30\times10^{-65}<h_S A_S/2$ and truncation is below $5.01\times10^{-43}$. A correctly measured nonzero first column exceeds its tolerance by more than four orders of magnitude. The controller treats the other column as structurally zero only when the physical contact test and the measured null interval agree.

For the other forced actions, denote the count by $N$, the perturbation by $h$, the derivative allowance by $A_1$ and the mean allowance by $E$. The retained design uses $N=10^{72}, h=10^{-10}, A_1=10^{-17}, E=10^{-30}$. For each conditional mean, we record the numerator and denominator jointly. Conditional on the set of survivors after evaluation, we use their number to calculate the interval width. The probability that fewer than $N/2$ survive is at most $\exp[-2N(.999-.5)^2]$ by the Bernoulli bound. For numerator and denominator errors at most $c<.004$, the ratio error is at most $2c/(.004-c)$ by cross multiplication. The smallest required live denominator exceeds .25. The conservative lower bound of .004 also accommodates the optional quiet comparison. At the full retained count $c(N)<5.214\times10^{-35}$ gives a nominal bound below $2.61\times10^{-32}$. For an actual count $k$ between $N/2$ and $N$, the logarithm in the width is no larger than at $N$, so $c(k)\le\sqrt{2}\,c(N)$. Even using $2c(N)$ gives $4c(N)/(.004-2c(N))+10^{-85}<E/4$ on both schedules. Thus $2E+2\times10^{-85}< h A_1/2$, and the derivative truncation is $5\times10^{-19}<A_1/4$. The reference uses the common count $10^{166}$, step $10^{-27}$ and tolerance $10^{-46}$, with $E=10^{-76}$. Both pass the same checks.

For the coarse common derivative bound of 300, write $F(k,1,t)=1-e^{-(k+1)t}-\int_0^t e^{-(k+1)v}\,dv$. Up to order three on the local difference intervals, derivatives are bounded by $t^j e^{-(k+1)t}+\int_0^t v^j e^{-(k+1)v}\,dv$, with $k\ge2.99$ and $t\le2$. Each C column varies only one factor. For X the third derivative of the sigmoid is bounded by $(\log19)^3$, and for $\exp(-z)$ with $z=\mu t e^{-x}$ the third derivative is $(z-3z^2+z^3)e^{-z}$. The work coefficient is bounded by one and the death convention at most doubles the derivative. The mixture weights at the strobe are independent of these \emph{post-strobe} perturbations. These bounds cover the two signed-score conventions, including the factor of two for protected rows.

The wire width $\sqrt{\log(12/\alpha)/(2\cdot 2\,10^8)}$ is below .002. Each of the three wire groups pays for $5\,10^9$ frames. The minimum cue frequency .1 exceeds the required .04. For the policy arms, a fixed allocation of 32 opportunities per requested frame also exceeds the requirement. Apply the same Bernoulli bound to each shortage. The interval width for the fitted polarity arm $\sqrt{\log(2/\alpha)/(2\,\mathrm{screen})}$ is below .005 in both designs. The fair polarity gap in C exceeds .040. X has no occupied replacement contact, so the installed position is retained. The threat probes have $10^{10}$ observations each, with twice the retained radius below .001. Compare the lower endpoint to .185 for eligibility, and the upper endpoint for stable safety. An interval that straddles the threshold does not establish eligibility for release.

\subsection{Decision margins}
For a terminal rate $k$ with a competing loss rate $b$, let $F(k,b,t)$ be the chance of success by time $t$.
Use the complete joint masses, conditional on surviving evaluation. For each orientation, prior and permissible command, sum over the fresh input, socket and motion. The prior probability of a flip is .5 in the ordinary cell, .35 on a threat cue and .005 on a quiet cue.

In C let $k$ be the productive rate, $b$ the competing waste rate, $\lambda$ the strain loss rate after socket engagement and $d$ the constructor loss rate. With input sign $e_{\rm in}$ and settings $x,y$, the socket probability is $e^{-\lambda} F(k,b-\lambda,1)$, where $F(k,b,t)=k(1-e^{-(k+b)t})/(k+b)$. The service contribution is the actual tip factor times $e^{-2d}F(50+x,1,2)F(4+e_{\rm in}y,1,2)$. In X the short protected test has duration two. Write $\mu$ for the baseline holding hazard and $T$ for the half-period allowance. For a terminal evaluation multiply the prefix factor $e^{-\mu T}$ by $e^{-\mu e^{-x}(T+1)}(1-e^{-10})$ and the appropriate logistic lottery. The loaded port contributes its own survival. Absorption contributes $-1$ to every margin. The calculation retains outcomes with a missing socket or low-rate service. For the signed and additional comparisons, the sums use the outcomes of high probability, with the explicit error bound derived below. The \emph{simulation} samples the outcomes of both comparisons.

For the short measurement in C, let $\Delta=10^{-6}$ and write $k_i$ for repair rate $i$. During this interval the probability of repair is $a_i=F(k_i,1,\Delta)$ and the probability that the race is still undecided is $u_i=\exp(-(k_i+1)\Delta)$. Thus $h_i=a_i+u_i$ is the probability of avoiding loss in that race and $S=e^{-d\Delta}h_1h_2$ is the joint survival probability. With work capacity $W_C=1000K-2$, the positive contribution to the work margin is
\begin{equation}
 S(W_C+1)/(W_C+2)-e^{-d\Delta}(a_1h_2+a_2h_1)/1000 .
\end{equation}

The corresponding contributions are $S$ for the constructor and $e^{-d\Delta}(a_i+u_i/2)h_{3-i}$ for each damage margin $i=1,2$. An unresolved repair contributes half its full value. Failure contributes $-1$ to every margin, so we subtract $1-S$ from each expression. In X the early reading is insensitive to the action. Because the second column cannot then be certified, the common protocol proceeds to the next longer exposure. On success the terminal X margins use the stock $B-\mathrm{debit}+R\,1_{\{e_{\rm in}<0\}}$, where $B=2K+2$ and $R=B+1$ is the delivered amount denoted by $r$ in Table~\ref{d:tab:U196}. A pair of independently forced terminal rates checks each displaced endpoint. Release by signed comparison of the two arms and fresh admission are separate tests.

The VCM rule in Section~\ref{d:block:8} uses the upper threat estimate $u$ to weight the physical loss and the lower estimate to determine eligibility. Let $q_i$ be each positive shortfall and $\omega_i=u q_i/\sum q_i$. With $J$ the matrix of the derivatives of the four margins, the gradient $g$ has components given by $-J^\mathsf{T}\omega$ using all four rows. For a mean allowance $E$, the conservative weight incorporates both the mean estimate and a positive shift of $E$. The one-coordinate error in $u$ is at most $2E$ and the aggregate shortfall error is bounded by $8E$. Direct normalisation gives a weight error at most $2E+16E/q_{\min}$, where $q_{\min}=10^{-6}$. The denominator can be the measured sum or the true sum by interchanging the two weights. Using $A_1$ for the derivative allowance, we obtain the gradient error bound $E_g$ given by
\begin{equation}
 E_g=A_1+300(2E+16E/q_{\min})+10^{-86}.
\end{equation}

The last allowance covers rounding the stored coefficients. The resulting retained error is below $1.001\times10^{-17}$. As an independent check, we evaluated the finite sums directly with a symmetric displacement of $10^{-32}$. The resulting bounds on the margins are rounded outwards. The diagnostic derivative truncation is at most $5\times10^{-63}$, separate from the learner's step size.

Table~\ref{d:tab:U227} gives observed extrema with known fixtures. Table~\ref{d:tab:D36} bounds the corresponding quantities before sampling in the reference design. The ratio is $|g_1/g_2|$ and the projected fraction is the fraction of gradient gain left after protecting the old response.

\begin{table}[htbp]
\caption{Sample extrema for both response coordinates with known fixtures.}\label{d:tab:U227}
\centering
\begin{tabular}{@{}lrr@{}}
\hline
Quantity&C&X\\
\hline
Maximum ratio & 0.005421 & $3.575\times 10^{-10}$\\
Minimum projected fraction & 0.9999706 & $1-1.28\times 10^{-19}$\\
Minimum terminal component & 0.24674 & 0.33565\\
Minimum gain on a high report & 0.081939 & 0.899959\\
Minimum loss on a silent change & 0.0003266 & 0.899959\\
\hline
\end{tabular}
\end{table}

\begin{table}[htbp]
\caption{Strict bounds across required cells and both signs. The ratio has an upper bound. All other entries are lower bounds.}\label{d:tab:D36}
\centering
\begin{tabular}{@{}lrr@{}}
\hline
Quantity&C&X\\
\hline
Shortfall sum & $8.55\times10^{-6}$ & .770\\
First magnitude $|g_1|$ & $8.65\times10^{-11}$ & $5.85\times10^{-11}$\\
Second magnitude $|g_2|$ & $5.26\times10^{-9}$ & .0101\\
Ratio with uncertainty & .0321 & $2.22\times10^{-8}$\\
Selected decision gap & .000293 & .899\\
Protected fraction & .9989 & .9999\\
\hline
\end{tabular}
\end{table}
The table includes direct cue forecasts for the projection check. The ordinary fair direct comparator is evaluated for survival only. Its work margin can be negative. Selection requires all four nonnegative floors at every reachable leaf of a selected program. At the selected direct leaf for a quiet cue and at the leaves for M and P, the minimum exceeds .09. The high line has the correct signed gradient and terminal direction. The silent fallback in C has a gap above .00022 even with the small loading probability. Both before and after accounting for evaluation, M exceeds P by more than .10, and P exceeds the direct policy by more than .001 in active cells. The independent calculation verifies these strict inequalities without supplying decisions to the controller.

At the fitted detent, the AFM projection of Section~\ref{d:block:7} removes the first component and retains $1/(1+(g_1/g_2)^2)$. Scaling by $2/\|g\|_\infty$ changes the second component by exactly two units. The norm is below 2.25. The stable row alone gives rank one. Both rows together give rank two. A local piecewise linear correction keeps the old output fixed. Even in X the high-line bounds $|g_1|>3\,10^{-11}$, stable slope $>3.39\,10^{-36}$, and $|g_j|<300$ give a strictly positive first importance update after scaling by $2^{384}$ and dividing by eight. The signed traces do not authorise release on their own. Validation of the new row excludes all marks used for the old row.
\subsection{Conditional evidence and numerical errors}\label{d:num:D64}

\textbf{Sampling by physical stratum.} Within each calibration stratum, the simulator first samples population counts from the killed race and charges the corresponding repairs and transfers. In X, for example, a transfer selected by the lottery may precede a later death. Its probability is the lottery probability multiplied by the difference between the integrated arrival mass and the completion mass. In C the paid repair counts distinguish zero, one and two completions before absorption. Conditioning on the earlier branch factorises the joint multinomial law. The simulator retains all the branches, but the controller can use only the permuted readings it has paid for, the feasible commands and the mark counts.

\paragraph{Decisions from grouped observations.}
We bound the error from grouping observations \emph{within} each physical stratum. Given an arm total, the indices of its successes are exchangeable. To bound one block, let $S_0$ contain $N$ nonnegative exponential weights $w_i$ and let $P(S_0,n)$ sum products over ordered selections of $n$ distinct indices. The sums $P(S_0\setminus\{i\},n)$ are oppositely ordered to $w_i$, by separating the terms containing a given second index from those that omit it. Their sum is $(N-n)P(S_0,n)$. Summing the pairwise product differences gives
\[
 N P(S_0,n+1)\le \Big(\sum_iw_i\Big)(N-n)P(S_0,n).
\]
Since $P(S_0,0)=1$, induction bounds the average product by the $n$th power of the average weight. The exponential bound for sampling with replacement thus applies to a block drawn without replacement.

Given the totals, let $g$ be the distance of the pooled score from the decision boundary. For $b$ blocks of length $n$ the probability of an exceptional allocation is at most $4b\exp(-ng^2/2)$ for two arms, as one arm must move by $g/2$ and both tails are allowed. For a one-sided validation check, the corresponding probability is at most $b\exp(-2ng^2)$. Couple all exceptional allocations to an initial interval of a new uniform variable $U$. If its first binary one is at position $k$, then $U\ge2^{-k}$. We accept the common decision only if the upper bound is below $\exp(-.693147181 k)$. Otherwise the calculation stops and records the comparison as unresolved. This can occur even for a valid assignment. For a conditional bound $e^{-L}$ the stop probability is at most $\min(1,2e^{-.999L})$ by the geometric tail of $k$.

To integrate over $g$, fix a lower bound $a>0$ on the true gap after rounding and transfer allowances, before the draws. Let $r=1$ for signed pairs and $r=2$ for validation, with $S$ the centred sum on the signed scale in the correct direction. Set $g$ to zero on a wrong or unresolved pooled decision, and otherwise use the distance towards the correct side. Then $S\le rnb(g-a)$. The conditional chance of a wrong decision or a stop is at most $8b e^{-.999r^2ng^2/2}$, a bound that is automatic at zero. With $z=-.999ra/(b+1)$, completing the square gives
\[
 -.999r^2ng^2/2\le
 -.999r^2na^2 b/[2(b+1)]+zS-nbz^2/2 .
\]
The conditional exponential bound at entry to the stratum therefore gives
\[
  \PP\{\text{wrong pooled decision or stop}\}
  \le 8b\exp\{- .999r^2na^2 b/[2(b+1)]\}.
\]
For screening, fitting, the second slope, validation, the signed comparison and the extra comparison take $.06,.08,.00000549,.0256,.038,.75$ respectively, each reduced by $10^{-10}$. For a screen with the wrong sign, the bound counts the probability of reaching the fitting stage once. Bounding $8b$ at the upper and $b/(b+1)$ at the lower end of each of $[1,64]$ and $[65,N]$ gives log bounds below $-680$ and $-1144$ for the reference and retained schedules, respectively.

When the decision depends on a trace, we reconstruct the final observations in order. Given $u$ successes among $n$, the last indicator is one with probability $u/n$ and leaves a uniform set of the remaining successes. Repeating this in the two streams respects their physical order. For $Q=2^{12}$ and divisor $2^j$ a trace update has the form
\[
 q\longmapsto q+\left\lfloor[(a_1-a_2)Q-Q/256-q]/2^j\right\rfloor ,
\]
where $a_1,a_2$ are the binary readings. The map is monotone and preserves $[-2Q,2Q]$. If the updates from the two extreme values agree, the result is the same for every possible earlier trace. Otherwise we extend the suffix until the words agree or we reach the stored state. The instrument emits one bit.

\textbf{Independent check of coverage.} For each fixed command, finite mixtures give an independent reference for survival, joint probabilities, conditional margins, event labels, sensor contrasts, risk coverage and the marks at commissioning. Learning is complete before this comparison begins. Neither the reference values nor the outcomes of failed individuals influence table selection. For the reference expectations, the error due to aggregation is bounded by the sum of the preceding tail probabilities for the signed comparison, the additional veto and admission under a match, together with the corresponding false-positive probabilities under a mismatch. Each is below $10^{-150}$ per command in both configurations. For a mismatch the screen mean is below $-.08$, so even reaching the fit has the required bound. For a match, use the actual distance to .2 after deducting the validation radius. Even after taking a union bound over the branches of one observation and inverting the ratio at .004, the error is much smaller than $10^{-85}$. This bounds the error in an expectation. Unusual marks may still occur among the shadow observations over a lifetime.

The physical error bounds include failure during material preparation. For a word of length at most 13, a Poisson clock of mean $10^4$ misses growth with probability bounded by $13(10^4)^{12}e^{-10000}<e^{-9000}$. Maturation, replacement of one or two links and cap filling have the same or a smaller allowance. Doubling the bound for a joint growth and maturation block still leaves slack. Opposite-tip failure across 2048 independent candidates is below $2^{-2048}$ plus the clock allowances. The envelope retains the occupied spacer on prefixes and actual regrowth on failures. One or two required fuel groups multiply the supply by a fixed finite factor. The rate $10^{490}$ satisfies $\lambda/W>\log(2\cdot10^{200}W/10^{-300})$ even at the largest cap. The leak, slow fuel and ordinary auxiliary rates stay fixed. Even $10^{20}$ exposed components over $10^{200}$ at $10^{-340}$ give integrated loss below $e^{-250}$. Metering is by the guarded aggregate input, with no free per-packet counter. The separate old-duty loss is sampled at its full declared probability .00002. In the operating trials, the work balance in C includes a refill after each successful cycle for which replenishment is affordable. The chance of a missed physical fill enters the analytical allowance above. The X trial charges a new input. A separate upstream reserve, when present, has its own receipt and spending history.

A hidden switch has rate $a=10^{-10^{220}}$. For every eligible finite prefix of marks within a frame, a path without a switch can realise the positive-probability binary outcomes on the varying fixture, finite socket successes, private bits and prior draw. The lower bound is uniform over these prefixes. The local lottery probabilities lie strictly between zero and one, the low-rate service probability exceeds .00035, and opposite-tip completion has positive mass bounded using the group event. Common stable marks factor out. The coarse lower bound $\rho_*=10^{-10^{205}}$ on the no-switch prefix probabilities allows a surprisal of up to $10^5$ decimal digits per unit over $10^{196}$ units. There is no conditioning on a particular continuous timestamp. With $q\le aD$ and $D\le10^{200}$, $q/[(1-q)\rho_*]$ remains below $10^{-1000}$, also after differencing or a factor of $10^{390}$. Each new ordinary input is fresh, so past trace contents and the paid history at entry can be fixed. Claims about a stored row are evaluated at its commitment frame. Bounding the posterior probability of a switch within a frame does not require a likelihood bound for the entire trajectory.

\textbf{Sampling a binomial count.} For $n$ trials with success probability $p$, the count is deterministic if $n=0$, $p=0$ or $p=1$. Otherwise, if $p>1/2$, count failures and subtract their number from $n$. Continue to denote the probability used for sampling by $p$. For $np<8$, each geometric wait is the floor of $\log(1-U)/\log(1-p)$ plus one, with a fresh uniform draw $U$. If the first such $U$ satisfies $U\ge np$, the count is immediately zero. For $np\ge8$ put $m=\lfloor(n+1)p\rfloor$, $f=(n+1)p-m$, $v=np(1-p)$, $d=\lfloor5\lfloor\sqrt v\rfloor/4\rfloor+6$. The mode $m$ uses the exact integer ratio of the stored value of $p$. Let $j$ count the leading zeros in a sequence of fair bits. Draw a point uniformly from two tiles of $d$ integers each, starting at $m+jd$ and $m-1-jd$ in opposite directions. Reject outside the support. Writing $P(k)$ for the binomial mass at the candidate count $k$, the adjacent ratio is
\begin{equation}
 \frac{P(m+i)}{P(m+i-1)}
 =1-\frac{i-f}{(m+i)(1-p)} .
\end{equation}

Reflection gives the same formula on the other side, allowing $f=1$ at a tie. Summing $x\le-\log(1-x)\le x/(1-x)$ gives, for distance $t=|k-m|$,
\begin{equation}
 \frac{t(t-1)}{2(v+t+1)}
 \le -\log[P(k)/P(m)]
 \le \frac{t(t+1)}{2(v-t-1)}
\end{equation}
where the right bound is used only for a positive denominator. For $d\ge1.25\sqrt v+3.75$, the lower bound at $d$ exceeds $\log 2$ by substitution. Since the adjacent ratios decrease, the loss in log mass is at least as large in each subsequent block. Thus $P(k)/P(m)\le 2^{-j}$. Accept with probability $2^jP(k)/P(m)$. Multiplication by the proposal mass cancels the tile factor exactly. The proposal mass of any supported $k$ in tile pair $j$ is $2^{-j}/(4d)$. Hence the probability of acceptance is $1/(4dP(m))$. The argument uses real arithmetic.

The fast filter evaluates the variance and log-uniform statistic in double precision and uses these bounds when $t<.9v$ and $j<512$. It allows for rounding by $10^{-10}(1+y+\mathrm{upper})$, where $y=-\log U+j\log2$ and $\mathrm{upper}$ denotes the upper bound. The restriction $t<.9v$ alone does not imply $v-t-1>0$. For example, $n=16,p=.5,t=3$ gives zero. A variance guard requires high precision whenever $np\ge8$ and $v<10$. It preserves the mode, tiles, random bits and uniform acceptance draw. At $v\ge10$ the distance restriction ensures a positive denominator. When $10<v\le10.03$ and $t=9$, the upper bound exceeds 1499, above the largest possible test statistic $(1153+511)\log2<1154$. In this range the filter can therefore only reject conservatively or require further refinement. Otherwise the denominator is at least .03 for $10\le v\le20$ and exceeds $.05v$ above 20. The resulting amplification is below 700. Assuming 20 ordinary relative roundings, this amplification lies within the $10^{-10}$ allowance. This estimate does not cover every conversion, branch test or library operation.

The paired comparison of physical outcomes uses identical random draws with and without the variance guard. It excludes the commissioning verdict, the random outcome of the incumbent duty, the signed decision and the terminal action. The 10,000 retained-design starts, 640,000 C report prefixes and 640,000 X report prefixes had minimum central variances of 13.0315, 109.7880 and 377.8707, respectively. Neither these trials nor the 132 additional retained acquisitions entered the low-variance range. Among 154 reference starts, including the joined controllers, twelve calls had variance below ten. The minimum, 8.01808, lies above the unsafe range for distance seven. The two procedures give identical receipts on these draws. The comparison adds no independent observations.

When the initial test is inconclusive, the higher-precision likelihood calculation uses $\log(n!)$ directly below $10^6$ and the expansion through the $n^{-19}$ term above it. An elementary remainder check suffices. Put $G(n)=(n+1/2)\log n-n+\tfrac12\log(2\pi)+\sum_{j=1,3,\dots,19}c_j n^{-j}$ with $c_j=B_{j+1}/(j(j+1))$ in terms of Bernoulli numbers and $x=1/n$. Then $G(n+1)-G(n)-\log(n+1)$ is
\begin{equation}
 (1/x+1/2)\log(1+x)-1+\sum_j c_j x^j[(1+x)^{-j}-1].
\end{equation}
The exact coefficients through $x^{21}$ vanish. Each remaining alternating series is bounded by the first omitted magnitude for $x\le10^{-6}$. Exact rational arithmetic bounds their sum by a value below $10^6 x^{22}$. Summing over larger $n$ gives error below $10^6 n^{-21}$. The constant follows by integrating $\sin^m$ on $[0,\pi/2]$. Integration by parts gives $I_m=(m-1)I_{m-2}/m$, and $I_{2n+2}\le I_{2n+1}\le I_{2n}$ squeezes their adjacent ratio to one. Substituting $I_0=\pi/2,\ I_1=1$ gives $\binom{2n}{n}\sqrt{\pi n}/4^n\to1$, fixing the limit of $\log n!-(n+1/2)\log n+n$ at $\log(2\pi)/2$. The calculation compares factorial differences with a $10^{-110}$ guard, then evaluates the same numerator using log-gamma at 2048 and 4096 bits if required. The largest terms are below $10^{200}$ in 1280-bit reference arithmetic and $10^{141}$ in 1024-bit retained arithmetic. An error of 100 units in the last place is below $10^{-155}$ and $10^{-163}$ respectively. If the comparison remains unresolved, the calculation stops and preserves the random states.

The paired reliability comparison draws a 1152-bit integer $k$ for each uniform midpoint $(2k+1)/2^{1153}$. Its numerator can require 1153 bits. At 1024-bit precision a midpoint can round to one, where the geometric inverse uses $\log(0)$ and cannot return a finite integer. The completed trials did not stop at this endpoint. The integer comparison in Section~\ref{num:precision} avoids this rounding step. For a geometric gap there are at most $n+1$ relevant boundaries. For a split of $n$ marks with absolute probability error $\delta$, a common uniform for each Bernoulli pair bounds the chance of any disagreement by $n\delta$. More generally, couple the exact and numerical categorical transitions up to the first disagreement. For node $v$, let $N_v$ count exact visits and $\delta_v$ bound the total variation error of a single transition there over common prefixes. Summing first disagreements gives an error at most $\sum_v \E[N_v]\delta_v$.

Small divisors in conditional probabilities can be handled before normalisation. Let $p_i,\tilde p_i$ be exact and numerical joint child masses with positive sums $a,\tilde a$. The triangle inequality gives
\[
 a\,\Big\|\frac p a-\frac{\tilde p}{\tilde a}\Big\|_{\rm TV}
 \le \tfrac12\Big(\sum_i|p_i-\tilde p_i|+|a-\tilde a|\Big)
 \le \sum_i|p_i-\tilde p_i|.
\]
Branches of zero exact mass make no contribution. If only the numerical sum vanishes, the last bound still covers the whole exact branch. This controls normalisation of joint masses. Count errors in subsequent arithmetic separately. Small complements such as the X arrival-minus-completion probability are computed before conversion.

With at most $10^{196}$ marks and $10^6$ charged contributions per mark, a uniform error budget of $10^{-287}$ per contribution suffices for $10^{-85}$ in total. The numerical estimate allows $10^{10}$ absolute rounding units per charged contribution. At the lower precision, the propagated error is $10^{202}\cdot10^{10}2^{-1024}<10^{-94}$. This estimate is conditional on the local error allowance. The bit precision and comparison guards alone give no certificate for every host operation. The controller stores the exact work fraction using integers and rounds gradients and sensitivities on the declared $10^{-90}$ scale. The gain test uses exact rational products because binary64 summaries cannot resolve the last digits of a gain close to one.

\subsection{Scope of the variance guard}
The guard affects only numerical sampling. The paired comparison covers the reliability trials and library acquisitions. Trials with known fixtures use a separate sampler. For exploratory comparisons, we bound the probability of entering the low-variance range. Even in the shortest forced split of a signed arm in C, the number of failed fixtures has expectation at least $0.166(838860)$. Its conditional paid-repair proportion is between $5.24\,10^{-5}$ and $9.17\,10^{-5}$ at the centre, with mean paid counts above 11 on each shortest partial arm and above 109 on the full ones. The matched parameters pair the larger proportion with the smaller failure rate.

The reference private route validation count is at least $2^{20}$ and is used only after a positive fit. Even the weakest matched variation at $d=5\times10^{-6}$ puts the conditional mean near 8.01 in that smaller validation block. The variance can therefore enter the range that requires higher precision. The validation success count is drawn first. The guarded and unguarded samplers use identical seeds for this diagnostic. Of 916 small-variance calls, six lay in an interval where the shortcut could fail. The recorded counts, sample traces, work balances and outcomes agree for both samplers, including 1,307 stays and 1,304 flips out of 1,600 each.

For the other operating comparisons the shortest signed split in X still has expected incomplete mass above 38. At a complete P extra block its short-window conditional remainder has minority mean below 8 even with all 8,192 trials. In C on a matched P extra arm the large splits have remaining means in the hundreds or larger and the late paid tail has mean below 1. On a mismatched arm with low loading, the variance guard can apply to a repair split only after at least 31 delivered demands, since the reflected live probability is below .266. With $m=8192(.00045)$ the probability is bounded by $\exp[31-m-31\log(31/m)]<1.6\times10^{-17}$ per block by the exponential moment bound. Even 100,000 such blocks give less than $2\times10^{-12}$. Other large conditional counts would have to move by many hundreds or thousands of marks from their means, with smaller bounds by the same calculation. This last bound applies only to the exploratory operating comparisons. For the prespecified trials, the direct comparison of recorded receipts applies.

\subsection{Integer comparison of probabilities}\label{num:precision}

The fresh commissioning and decision experiments use the same physical prices and sample sizes per exposure as their respective schedules. We specify their numerical law because small absolute errors can be consequential when the number of exposures is large.

For the catalytic device, let $a$ be the set of sites already repaired, $h_a=d+\sum_{i\notin a}(1+k_i)$ and $p_a(t)$ the probability of being alive with repaired set $a$. Solve
\[
  p_a'=-h_a p_a+\sum_{i\in a} k_i p_{a\setminus\{i\}},
  \qquad p_a(0)=\Ind{a=\varnothing}.
\]
In increasing order of set size, an incoming exponential $c e^{-h_b t}$ from the $i$th predecessor contributes $k_i c(e^{-h_b t}-e^{-h_a t})/(h_a-h_b)$. Only strict subsets enter and their rates are strictly larger. Add the absorbed mass $(d+\#\{i\notin a\})\int_0^t p_a(s)\,ds$ separately for each repaired set. This retains payments made before death. In X, with hazard $z$ over a prefix of length $L$ and the final unit, the complete mass is $c=e^{-z(L+1)}(1-e^{-10})$ and the mass reaching contact is $a=e^{-zL}F(10,z,1)$. Split $c$ and $a-c$ separately by the transfer lottery. The delivered amount incurs a charge even if the system subsequently fails. In X both experiments evaluated the four protected dry tests with the additional low load $R$. The paired reliability trials recorded only the base load in the supply and discard accounts. For the physical balance add $4R$ to each account per complete set of tests, as in the fresh commissioning experiment. This leaves the net debit and the displayed precision of the mean supply in Table~\ref{d:tab:T120} unchanged. A one-packet contrast first charges an identical read on both branches, leaving room even at capacity. For each fixture, an index fixes the selected subgroup of observations. Selection by equality of the group \emph{size} can return two groups when exactly $2m$ responses are available for a requested $m$. In the wire example that possibility costs at most $6e^{-4000000}$ by the frequency bound.

In each split use the mass of a child divided by the remaining mass, leaving the largest child last. Sequential binomial probabilities multiply to the multinomial probability since the intermediate masses and factorials cancel. Round $p$ to the nearest multiple of $2^{-1152}$, rounding ties upwards. Rational comparisons are exact. For transcendental inputs the two directed endpoints must give the same integer. The integer interval scale is $10^{-400}$. Products and quotients round outwards. For exponentials, reduce the magnitude of the argument by repeated halving to at most .01. Use the nonnegative argument and sum through a term whose upper bound is at most two lattice units. Increase the upper endpoint by one unit for the geometric remainder, undo the halvings by repeated squaring and take reciprocals as needed. For logarithms reduce by powers of two to $u\in[1,2]$ and sum $2\sum_{j\ge0}v^{2j+1}/(2j+1)$ with $v=(u-1)/(u+1)$. With lattice unit $\Delta=10^{-400}$, stop when the upper bound on the last retained odd power $v^{2j+1}$ is at most $2\Delta$. Since $0\le v\le1/3$, the omitted tail is at most $4\Delta v^2/(1-v^2)\le\Delta/2$, including the factor two. With at most $10^{202}$ threshold positions per acquisition, coupling to the unrounded probabilities costs at most $10^{202}2^{-1153}<10^{-145}$. In fact, each of fewer than $10^{196}$ shells has fewer than 100 splits or external gates, and even eight children per split leave room for cues and private marks. Physical and statistical exceptions are separate.

For the count sampler let $v_0=\lfloor np(1-p)\rfloor$. Apply the ratio bounds above with $v_0+t+2$ on the lower side and $v_0-t-1$ on the upper side. Use the filter only at $v_0\ge10$ with positive denominators. A private prefix of $s$ bits representing integer $x$ restricts the uniform to $[x,x+1]/2^s$. At a proposed $k$ use directed bounds on
\[
 \log\frac{m!(n-m)!}{k!(n-k)!}
 +(k-m)\log\frac{p}{1-p}+(s+j)\log 2-\log x ,
\]
substituting $x+1$ for $x$ at the lower end. If the prefix is zero or the sign remains unresolved, append bits to the same prefix. The initial integer filter uses a bounded mantissa interval including all suffixes. The fallback uses directed rounding for the logarithm and log-gamma functions. Geometric waiting times similarly require agreement of the two integer floors or proof that the wait exceeds the trials remaining.

The precision bounds assume correct directed library operations and fresh independent fair bits. At $s=3072$ the arithmetic precision is at least $s+64+\operatorname{bitlength}(n)$. Log factorials have magnitude below $500n$, log odds below 800, and fewer than 32 directed operations contribute at most $2^{15}n 2^{1-\mathrm{precision}}$ each, including amplification by integer multiplication. The total endpoint error is below $2^{-s-40}$. The probability of a final ambiguity is therefore at most $8\,2^{-s}$ per proposal, allowing both proximity to the threshold and a zero prefix. The mean number of proposals is $4dP(m)\le4d<10^{100}$. Summing over the expected visits to at most $10^{202}$ output calls gives a bound below $10^{-600}$. For the geometric wait, at $s=4032$ the log numerator has magnitude below 3000 away from the endpoint one, the denominator has magnitude at least $2^{-1152}$, and the quotient is below $2^{1164}$. Two directed logarithms and division move the endpoints by less than $2^{-2860}$. Since $1-(1-p)^r$ has derivative at most one for $p\le1/2$, an unresolved boundary costs at most $2^{-2857}$ per relevant integer, including the terminal endpoint. Even $n+1$ thresholds, $n\le10^{196}$ waits and $10^{202}$ outputs give a bound below $10^{-260}$. The calculation records any final decision for which the numerical bounds are inconclusive. These arithmetic estimates concern sampling from the specified transition law. They cannot establish independence of a deterministic stream or the accuracy of the physical model.
\subsection{Uniformity over the covered starting states}\label{d:num:D106}

The unlabelled dry contacts identify the structurally independent fixture. The exact fractions returned by raw single-packet and damage probes identify the work and damage channels. The remaining channel corresponds to the constructor. The same learner enumerates the feasible pulse values returned on the contact bus. At an occupied port, it pays for both polarity probes. If the port is absent, the installed detent stays in place. The stable and route records each require a private screen, a fit, measurements of both coordinates and a frozen validation sample. The original boundary and word are assigned before these operations. The analysis does not reconstruct the identity of the individual from the sign of a learned estimate.

A live report requires the system to survive evaluation, the holding interval and use of the instrument. Write $p_{\rm eval}$ for evaluation survival, $e^{-\mu T}$ for holding survival and $p_M$ for survival at the port used by M. On a reversal in C, the high-rate socket must also be ready with the opposite tip. Denote the corresponding socket probability by $A_{\rm high}$ and set this factor to one when no socket is required. At each parameter vector the failure bound
\begin{equation}
 1-p_{\rm eval} e^{-\mu T}p_M A_{\rm high}+10^{-13}<10^{-7}/4
\end{equation}
covers the comparison and preparation tails above. On a stay, a false high report requires an incorrect signed comparison. X requires no socket. Past observations affect the bounded signed traces. The current comparison is still required. At entry both protected segments are active. On every covered row the threat selects the same unique comparison, both trace priorities agree and the current frame has independent marks given the registered draw. The bounds therefore hold uniformly over the covered histories, regardless of earlier signs or which calibrated table was selected. The statistical test itself concerns just four states fixed before the new draws.

For a correct reversal in C, restrict the path to successful motion, service, both repairs, fresh validation and two restored links. On a stay, keep the incumbent. In X, require the correct action, both maintenance payments, and fresh evidence after a write. The conservative lower bounds multiply the corresponding evaluation, holding, port, socket, movement and service factors and then subtract .02. The bounds above on switching, release, private fitting, preparation, disposal and refilling keep the omitted losses below .02 in total. The resulting lower bounds exceed .79 and .91 respectively across the three specified vectors. Once the same individual has restored its stock, cleared temporary memory and retained active evidence and working apparatus, we can multiply conditional probabilities along any fixed sequence as in Section~\ref{d:sec:scarcity}.

A failed return ends the counted history without cancelling any debit. In the reference and retained designs a failed copy washes the occupied links. Regrowth replaces at most the number missing. A failed transactional update leaves the original protected records untouched. The locked comparator still has a physical promotion contact. The transducer uses the same finite record transition function and prices.

At initialisation, the probability of a fresh matched frame is at least .49 after allowing for correct admission. Eighteen attempts and the preassigned old-duty allowance give
\begin{equation}
 p_A\ge1-10^{-4}-.51^{18}-.0005/4=0.9997695516729447\ldots
\end{equation}
by conditional multiplication. Here $p_A$ denotes the chance of commissioning. The initial allowance for support $10^{-4}$ is separate from the initial statistical allowance $.0005/4$ and includes the sampled $2\times10^{-5}$ old-duty mortality. Commissioning ends before the next ordinary challenge.

\subsection{Acquisition and operating budgets}
In this calculation one instruction allowance is $\mathrm{OP}=10^{40}$ bit operations, each priced at one packet. The work capacity $W_i$ is $W_C=1000K-2$ or $W_X=10K+14$. Write $R=r_x$ for the maintenance charge and $\mathrm{price}(P)$ for the additional physical reservation per P evaluation. Here $F$, $J$ and $U$ count blocks and exposures.
For each detent and cell the shared allocation covers one direct measurement at the centre and up to nine two-exposure probes. Each of M and P uses up to four forced commands, nine exposure probes and two terminal slope probes. There are two detents and three cells. This gives 60 shared arms, 90 for M and 90 for P. Only the executed arms incur debits. The work reservation covers all 240. Let $n_o$ count the other scheduled observations and $F_S$ the trials reserved for a stable record, in parallel with $F_V$ for a route record. Define $n_o=19+2\,\mathrm{screen}+3(5\times10^9)+12(10^{10})$, $F_S=4N_S+2(\mathrm{screen}+\mathrm{fit})+\mathrm{validation}$ and
\begin{equation}
 U=1+F_V+2(n+m)+2n,\quad
 F=32(240N+n_o),\quad
 J=240NU+n_o+18(F_S+F_V).
\end{equation}

$U$ includes a terminal shell, fresh admission after the action, the first signed comparison, P's additional block and an independent tag comparison. The 19 other observations include paired calibrations, dry contacts and probes of permissions and costs. The bound $F$ reserves more cues than are needed. $J$ bounds the number of trials, including nested copies, without counting any result twice. The material cap per C shell at maximum length 13 is $13+8+4096(13+2)+5=61,466$ packets including the two candidate feeds and wash capacity. X needs at most six. Each trial shell incurs a charge of $100\,\mathrm{OP}$ for preparation, dismantling and the associated accounting, plus the costs of a local read or fixed shadow prefix and of the reactions that actually occur.

The host incurs a scheduling and aggregation cost of $10^{29}\mathrm{OP}$ per forced trial in addition to the physically distinct local prefix. The loaded P shadow includes the activation charge. Acquisition also incurs the common costs of memory and initialisation, reading cues, executing instructions, maintaining the incumbent's service and making unsuccessful private attempts. Each shell exports its unused stock. During operation, the cost of the focal prefix already includes preparation, reading, erasure and renewal controls. Adding these operations to the focal debit again would count them twice. Local assay costs remain separate.

The reference and retained designs use upper bounds $J_*=10^{196}$ and $10^{137}$ on the trial count and $F_*=10^{170}$ and $10^{76}$ on the number of blocks, respectively. The two designs obey $J<J_*, F<F_*$. A sufficient nonlocal controller allowance is
\begin{equation}
 [110J_*+10^7+4F+(240N+1)10^{29}]10^{40}.
\end{equation}
Even adding $240N\,10^{240}$ puts it below $K=10^{480}$. The controller has 8192-bit words. Packet counts and accumulated work fit directly. The rounded coefficients use denominators of at most 301 bits. The larger denominators of raw work contrasts fit in the full words. A reserve of $12(301)+1500$ bits covers the fixed-point products and counters. The controller does not store the unbounded history index used in the analysis. The conservative bound on the instruction circuit $10^{12}8192^3<10^{40}$ includes bounded arithmetic, input latches and comparison. A storage allocation $2(10^6)8192(100)+10\,\mathrm{validation}\,8192+10^4(10^{40})+2(10^7)<10^{60}$ covers simultaneous records, rollback, protected arrays, traces and reused scratch. The separate high-precision calculation leaves the work charged to the simulated controller unchanged.

The time bound $5TF+8(18)(F_S+F_V)+10^{12}$ fits the specified $10^{200}$ old-duty interval. A block of $10^{40}$ operations at $10^{-50}$ time units per bit fits within $10^{-10}$ time units. A full $10^{69}$-packet padded instruction load fits within $10^{19}$ time, below $T/100$. The slots for each arm are scheduled serially, with separate power supplies for the shadow and the host. Direct activation, maintenance and fuel gates consume work in physical jumps. A jump does not require $K$ separate bit writes. The design reserves a rate of $10^{50}$ bit operations per time unit per active processor and $10^{490}$ work packets per time unit per active fill port. Growth groups use rate $10^8$ in a $10^{-4}$ window. The power supply must sustain those input rates and the store must be able to deliver the largest single jump. The model fixes energy per jump and clock rates. It does not specify a real pulse width from which to infer an instantaneous peak in watts. Both phases retain their full durations in the cost calculation. The two schedules share the same formation geometry, rates, operating hazards, storage capacities and total delays.

For a device $i$ with capacity $W_i$, a conservative bound on the total supply needed for acquisition is $C_A$, given by
\begin{equation}
 C_A=J_* W_i +K+F_*\,\mathrm{price}(P)+36R.
\end{equation}
This covers the shadow caps, fixed control budget, additional refills and old-duty work. For the rounded ceilings in Table~\ref{d:tab:T120}, use the actual trial bound $J$ in the first term. Substitution gives $J<J_*/10$ in both designs, and the remaining three terms total less than $74K$. Thus $1000KJ_*$ in C and $10KJ_*$ in X both suffice. We retain the larger $C_A$ in the comparison below. Each trial contributes once, either to common work or to the extra cost of M or P. This includes the unsuccessful acquisition. On a completed attempt common to both programs, P's additional precommitted activation costs $c_p=10^{240}$ even if its measurement fails. Deduct M's full prefix charge of $c_m=10^{69}$ from this difference. Both $p_A(.79)>.706$ and $p_A(.91)>.86$ already hold on the first attempt. Hence the least integer satisfying the sufficient work inequality is $\lfloor C_A/(c_p-c_m)\rfloor+1$. The preceding integer fails the strict work inequality. The sufficient count is below $10^{390}$ in both retained cases. The reference level allocation certifies only five returns. The calculated crossing for the reference design is therefore an extrapolation.

With the same complete learned library on both sides, the acquisition debit cancels in the restricted comparison. Both pay for M and P calibration because they evaluate both programs. Assigning the common cost and the incremental debits of a single route serves only to decompose the total cost. Deleting the other program would require a new selection experiment. The observed charge on each P assignment includes activation and the cost of the additional local block if completed. At the port the complete extra test precedes the loaded-port death check. The conditional block mean divides by completed blocks. The assigned mean divides by every assigned P attempt and includes every activation. Counts and failure-dependent costs can therefore differ. A sufficient condition for a complete path does not by itself determine the mean energy consumed before death.
\subsection{A lower bound on savings independent of the observed means}\label{d:num:D161}

Every successful reference start must reach the first stable sensitivity measurement. The event of reaching it is measurable before those draws and has probability at least $p_A$. Once begun, all four $10^{166}$-unit arms are specified before the column test. While the old duty remains active, each stable exposure in C has a probability of paid repair above .97. A successful X stable exposure also costs at least $K$ with probability above .97, independently of the value of the forced second actuator. One can deduct $10^{-4}$ again for any unplanned stoppage during the block without affecting the strict .97 lower bound. Thus reference expected measurements exceed $4(p_A-10^{-4})10^{166}$ after allowing for interruption, and expected work exceeds $4p_A10^{166}(.97)K$. Comparing just this one contribution against the \emph{entire} retained supply ceiling already gives factors above $3.8\times10^{26}$ in C and $3.8\times10^{28}$ in X. The analogous count factor is above $3.9\times10^{29}$. This calculation uses the charging rules for simulated blocks. The empirical comparison includes all the nested policy measurements as well.

We can also compute the exact expected reaction cost conditional on entering the first stable block of the retained design. Sum over the four perturbations and average the two assigned signs. For each arm, the expected cost in C is $N_S K$ times the sum of the probability of survival and the probability of one repair before death. X pays $N_S R[2c+p(c+\ell)]$, where $c$ is complete challenge mass, $p$ the transfer lottery probability and $\ell$ the mass firing before later absorption. Rounded to ten significant digits, these leading terms are $3.921567859\,10^{134}K$ and $1.999909200\,10^{135}K$ respectively. The exact balances retain the costs of all shadow prefixes, preparation, temporary storage on failed attempts and route measurements, even when rounding obscures their contribution.

\section{Acquisition and subsequent changes on the same device}\label{num:fresh}

The controller must discover the available responses from observations acquired at its own expense. An independent observer scores the outcome. The controller reads the permitted contacts, charges, fixture responses and record counts. It has no access to the scoring rule, the future demand, the latent orientation of the challenge or a table of the correct commands. We record the sign, authorisation, movement, survival, admission of a new claim and readiness for a future demand separately. A correct decision does not guarantee that the device completes the movement or remains ready.

\subsection{Starting from blank records}

For each combination of schedule (reference or retained), domain and installed sign, we assigned 2,500 independent starts with an eight-bit word. All eight groups used fresh draws. The analysis includes failures of the old duty and all unsuccessful calibration frames. The controller tests the contacts and commits its library. An independent observer then scores the recorded actions and responses. We checked the joint counts in each physical stratum against the law in Section~\ref{num:precision}. The experiment tests learning and selection conditional on this reduction and provides no independent validation of the reduction itself.

All 20,000 assignments met the coverage test. Under a null failure probability of at most .00023045, the prespecified upper binomial tail for four failures in 2,500 trials is below .002904. Three failures would not suffice for rejection at $.05/8$. Individual power exceeds .941 at failure probability .003 and .998 at .005. With no failures each simultaneous two-sided 95\% interval has lower endpoint $(.05/16)^{1/2500}>.997695$. The data are compatible with the analytical commissioning bound but cannot resolve its last digits. For instance, if loss of old duty at probability .00002 and absence of a match on 18 independent fair attempts were the only causes of failure, the chance of all these successes would be
\[
  [.99998(1-2^{-18})]^{20000}\simeq .62108 .
\]
The largest absolute response errors were below $7.129\,10^{-83}$ on the reference schedule and $7.344\,10^{-36}$ on the retained schedule. Among 150,259,382 binomial calls, 205,192 likelihood comparisons required refinement, including 15,417 at low variance. All numerical comparisons were resolved.

Table~\ref{num:loads} gives the work per assigned start. Measurements of route responses account for most of the cost in the reference design. In the retained design, the shared stable assay accounts for most of the cost. The mean debit ratios are about $2.185\,10^{56}$ for C and $3.051\,10^{56}$ for X. Equal weighting of the signs matters for this comparison. In X the two retained means are $2.35989\,10^{135}K$ and $1.63993\,10^{135}K$ because opposite orientations change the transfer lottery. In the retained samples the average numbers of C repairs and X transfers followed by later loss exceeded $7.7661\,10^{129}$ and $1.8000\,10^{98}$ respectively. A calculation charging only the surviving shells would omit those payments.

\begin{table}[htbp]
\caption{Work per acquisition in units of $K$. Each row combines 2,500 starts per sign. Supply includes unused exports. These are sample means under the stated schedule.}\label{num:loads}
\centering
\begin{tabular}{@{}llrr@{}}
\toprule
Domain & Schedule & Debit & Supply\\
\midrule
C & Reference & $8.5679491\,10^{190}$ & $1.0281619\,10^{194}$\\
C & Retained & $3.9215679\,10^{134}$ & $4.0000000\,10^{137}$\\
X & Reference & $6.1010230\,10^{191}$ & $1.0064000\,10^{192}$\\
X & Retained & $1.9999092\,10^{135}$ & $4.0000000\,10^{135}$\\
\bottomrule
\end{tabular}
\end{table}

\subsection{Accuracy at the time of the report}

In each of the four retained groups, the first start (index zero) met the coverage conditions. We tested each fixed state with 160,000 fresh attempts per condition (stay or reversal). All four C groups used the standard copying procedure without induced faults. Each assigned observation in C and X counts once.

Observation ended at the report. An interrupted, late, absent or incorrect output counted as a failure regardless of any subsequent repair.

All 1,280,000 reports were live and correct. In C the signed comparison suppressed 72 and 65 strained alternatives on the two stay arms. The system retained a physical load on every reversal. With a one-sided error allowance of $1/320$ per group, the upper limit on the failure probability is $1-(1/320)^{1/160000}<.000036052$, excluding $.00005$ in each group. The eight comparisons use a total allowance of .025. They cannot resolve an error probability as small as $10^{-7}$ or establish uniformity across starting histories. A combined test with four selected acquisition groups would be secondary because the joint comparison was not prespecified for those acquisitions.

\subsection{A paid trial and a retained reserve}

A separate paired experiment acquired its own starting states and supplied the same input and terminal opportunity to the two programs in each pair. In each domain, all eight independent reference starts completed commissioning, with 3,200 successful conditional repetitions. Each retained cost cohort used one acquired state. Table~\ref{num:paired} reports the four primary service contrasts. We verified payments and decisions for all 297,271 calls reached, including all 100,824 new admissions at the endpoints of their respective measurements. The reference cohorts contributed 40,063 in C and 54,017 in X, and the retained cohorts contributed 3,061 in C and 3,683 in X. In the reference sign comparisons the stay and reversal totals out of 5,000 were 4,076 and 4,133 in C, 4,761 and 4,747 in X. These sign comparisons are descriptive.

\begin{table}[htbp]
\caption{Survival on 4,000 new paired assignments per row. The last column gives the mean additional P debit per assignment in units of $K$. Both programs pay for calibration of the common library.}\label{num:paired}
\centering
\begin{tabular}{@{}llrrrrr@{}}
\toprule
Domain & Schedule & M & P & M alone & P alone & Additional debit\\
\midrule
C & Reference & 3,260 & 2,769 & 491 & 0 & 14,601.98475\\
X & Reference & 3,792 & 3,228 & 564 & 0 & 57,320.06000\\
C & Retained & 3,259 & 2,780 & 479 & 0 & 14,602.97775\\
X & Retained & 3,799 & 3,217 & 582 & 0 & 57,383.87250\\
\bottomrule
\end{tabular}
\end{table}

The difference per pair lies in $[-1,1]$. Each of the four means exceeds .05. If the expected difference is nonpositive, the probability of crossing that threshold is at most $e^{-5}$ by the bounded-variable inequality. At mean .10 or above the miss probability is at most $e^{-5}$. The comparison includes both the extra veto opportunity and the hazard of the loaded port. It cannot separate their effects at different prices or hazards. The equal-information implementation matched M throughout. Cutting or shunting supplied power left 1,651 C and 2,002 X survivors with no funded returns. Paid restoration recovered the matched response.

The two remaining primary comparisons use the reference schedule, stock for one turn and independent fair offers after service. Of 4,000 assignments per domain, 1,609 in C and 1,888 in X led to survival and a match to the input without a funded next turn. Both fractions exceed .33. If the event probability is at most .30, the probability of exceeding this threshold is at most $e^{-7.2}$. At .395 or higher the miss probability is at most $e^{-33.8}$. A union bound over these two and the four paired tests gives a familywise error probability below .05 and joint power above .973 at the stated alternatives. Different experimental families have separate error budgets throughout.

In the reference histories, removing all receipts after a one-turn opening still allowed 3,248 C and 3,802 X matched services on the first attempt. It left neither device ready for another ordinary turn. With a full opening store, C could instead meet the short schedule without further receipts. Its 1,429 completed five-period paths equalled the number under certain replenishment. Under fair offers, all five were present in 148 assignments in C and 127 in X. Of these, only 62 and 106 paths, respectively, also had five matched successes under M. This accounts for the rare funded completions without multiplying separately estimated probabilities.

With ordinary replenishment on the reference schedule, the numbers of fifth-period completions under M in C and X were 1,429 and 3,100, compared with 584 and 1,394 for P. Of the M completions, 54 and 106 never changed the detent, 1,158 and 2,504 changed it at least twice, and 45 and 105 changed it at every demand. In C the changes were material exchanges. In X, 2,534 histories made at least two paid deliveries and 93 made none. With transfer disabled, the isolated members achieved 1,967, 985, 498, 247 and 125 completions through the five successive ages. A fully informed observer with the same disabled transfer channel gave exactly those counts.

\subsection{From deposition to five consecutive changes}

We drew 400 new ensembles for each of the 55 combinations of dose and length in Table~\ref{num:formation}. The analysis covers all 48,012,800 regions, including those with nonconducting ends and those occupied only at the rear. Two independent Poisson inputs per position record adherent and nonadherent impacts. We tracked extension, strain, displacement, service, remaining partial links and their replacement at the wall. The independent observer reconstructed the genealogy without signalling success to the reaction process.

The event $B_{\rm new}$ requires a daughter produced by the front in the current pulse to take over its role, provide service and renew support. The event R requires a tested physical change between opposed tips, with service and renewal. The third event requires same-word service and two subsequent assessed transfers on that line. We observed 343,603 common-founder replacements and 339,554 current-pulse replacements. Of 61,910 assessed transfers with renewal, 35,282 involved direct descent and 32,194 used a fresh daughter. The stricter requirement of same-word service followed by two assessed transfers was met in 749 histories. A sibling can meet a common-founder condition without direct descent. This occurred during a pulse in 1,892 regions, although requiring direct descent in place of common ancestry left the first-hit totals unchanged.

The independent finite calculation sums the probabilities of the permitted events in temporal order at a single lane. If $p$ is the resulting first-hit probability, independence across lanes before the common controller is enabled gives $1-(1-p)^n$ for the ensemble. We compared the three observed frequencies at each setting with the corresponding probability enclosures. The prespecified tolerance was .11. Under the finite law, the probability of exceeding it is at most $2e^{-800(.11)^2}<.025/165$. A shift of .25 at one setting escapes detection with probability below $3.11\,10^{-7}$. No distance exceeded .11. The largest was about .05748 for R at $L=7$ and $\sqrt n\,x=4$. Four predictions fell outside pointwise 95\% Wilson intervals. The smallest inclusive equal-tail probability was about .02430. This broad test has limited power against small differences in ancestry.

The test of consecutive changes uses a separate sample of 100 ensembles at each of the lengths 5, 8 and 11 with $x=10/\sqrt n$. The 233,600 regions each received the same inhibited hardware, with $10^{60}$ bits reserved, a $10^{40}$-packet standby instruction and one reserved focal capacity of $1000K-2$. The system receives its initial supply only if the opening is enabled. This requires a conducting pressure path, a second rough stop, a clear rear and two front links. The opening cannot inspect ancestry, transfer history or a preferred sign. Every opened wall undergoes commissioning from blank records under each schedule. Within an ensemble the common calibration stimuli, cues and commitment signs are shared, while the response clocks remain individual. The two schedules reuse the material and stimuli.

\begin{table}[htbp]
\caption{Ensembles out of 100 containing a qualifying wall. Open denotes the physical opening criterion. At age zero a wall must also have $B_{\rm new}$ and R, a positive tip and successful commissioning. Columns one to five then require an unbroken sequence of actual changes at that wall. The last column counts individual qualifying walls at age five.}\label{num:five}
\centering
\begin{tabular}{@{}rlrrrrrrrr@{}}
\toprule
$L$ & Schedule & Open & 0 & 1 & 2 & 3 & 4 & 5 & Walls\\
\midrule
5 & Reference & 62 & 53 & 46 & 41 & 38 & 33 & 27 & 32\\
5 & Retained & 62 & 53 & 46 & 40 & 35 & 26 & 24 & 28\\
8 & Reference & 94 & 89 & 82 & 73 & 68 & 58 & 49 & 74\\
8 & Retained & 94 & 89 & 81 & 75 & 67 & 58 & 52 & 72\\
11 & Reference & 96 & 93 & 90 & 82 & 75 & 69 & 65 & 101\\
11 & Retained & 96 & 93 & 86 & 76 & 69 & 62 & 59 & 89\\
\bottomrule
\end{tabular}
\end{table}

Under the sampled conditions, all 678 openings in each design completed commissioning. The analysis includes every attempt reached after commissioning, 2,453 in the reference design and 2,340 in the retained design. Table~\ref{num:five} requires one wall to undergo five successive changes under the absolute inputs $-,+,-,+,-$, with service, a fresh claim, pressure, support recovery, paid replenishment and continuing region identity at each step. The assigned ensemble remains in the denominator even if it has no opening. At the null probability .01, the chance of at least five successes in 100 is below .003433, less than $.025/6$. The six prespecified one-sided tests all reject probabilities at most .01 under this conditional drive. Individual power exceeds .999931 at .17. Together, these six tests and the material tests use a total error allowance of at most .05. The two schedules use the same ensembles, so the resulting frequencies are paired.

For a single shared fair sign sequence, this particular branch contributes the conditional frequency divided by 32. For example, 65/100 gives .0203125. The same wall continues to receive external work and expendable material. The experiment demonstrates repeated transfer under those inputs. It leaves the construction of the controller and the supply ports as physical assumptions.

\subsection{An ordinary recovery mechanism with the same prices}\label{num:press}

We tested the press example in the proof of Theorem~\ref{nog} by exact enumeration. The incumbent provides service in both designs. In one it activates the press itself. In the other an external contact activates the press. The assessment, deadline and charges are identical. Each job lasts three clock units. An activated, funded press consumes three work packets and one blank even if the new part fails. A correctly set part that passes both tests enters the reserve or replaces the incumbent. A failed blank becomes scrap, as does the displaced carrier on a successful replacement. Inactive and underfunded attempts consume neither input.

We enumerated 384 jobs from four work inputs $(0,1,3,6)$, three blank inputs $(0,1,2)$ and five binary fields specifying challenge, setting, test, latch and reserve request. For each ordered pair we specified a third job whose setting and challenge were both opposite to the second challenge. Both tests passed, replacement was requested and no fresh work or material was supplied. We varied both initial seats, both mechanisms and all four patterns of contact interruption on job two. This gives $384^2=147456$ histories per stratum and 2,359,296 in total. Independently, 28 of the 32 binary settings fail acceptance, two reserve a part and two transfer the role. Grouping the jobs by the number of further presses the available resources permit,
\[
 \min\{\lfloor\text{total work supplied}/3\rfloor,
             \text{total blanks supplied}\}
    -\text{presses already operated},
\]
gives the expected counts by integer multiplication. No part placed in reserve is used during this experiment.

With both contacts intact, the histories, seat assignments and costs were identical within every pair. For each initial seat and mechanism there were 3,072 transfers on the first job, 4,992 on the second and 27,648 on the third. Only 1,728 histories included transfers on both later jobs and just 36 included transfers on all three. Of those with a transfer on the second job, 3,264 lacked sufficient combined stock for a transfer on the third. There were 114,132 histories with service and no transfer. In each intact stratum 470,016 work packets were spent and 267,264 remained. The 156,672 presses used one blank each. Of these, 8,064 produced reserves and 35,712 transferred the role, leaving 112,896 failed blanks. The 35,712 displaced incumbents also became scrap, bringing gross scrap to 148,608 items.

In the 33,324 histories with at least one transfer, the first displacement removed an original carrier. The other 2,388 displacements removed carriers made from supplied blanks. Thus the 294,912 supplied blanks comprised 138,240 unused, 8,064 reserved, 33,324 still installed and 115,284 discarded.

After a transfer on the first job, disabling the original seat on the second job left both histories unchanged. Disabling the successor contact instead eliminated the internally triggered second replacement in those histories. For each starting seat, the externally triggered arm still completed 120 transfers on the second job following a transfer on the first. Interrupting both internal contacts eliminated all transfers on the second job. Once contact resumed, the number of transfers on the third job rose to 79,872. Even an unsuccessful press can consume resources needed on the next job. This difference identifies a response to a specified intervention only if the external trigger remains available under that intervention. The intact records do not distinguish the source of the command or demonstrate a benefit at equal information and cost.
\section{Measuring losses under finite storage}\label{d:S:loss}
To isolate the effect of storage from the costs of commissioning and operation, we fix each local operating law and vary the resources available across periods. The storage experiment comprised 23,879,680 assignments across 119 runs. The sampling design specifies the physical laws, finite predictions and tolerances in advance. Table~\ref{d:tab:N15} gives the allocation. Each assignment in the feed comparison produced two observations. Each path counted once, even when it contributed observations at several ages or for several marks. The paths entered 41,878,999,142 periods or strokes, including failed attempts. This count excludes rejected proposals within each step and individual assay operations.

\begin{table}[htbp]
\caption{Allocation of assignments across capacities, correlations and timing rules.}\label{d:tab:N15}
\centering
\begin{tabular}{@{}lr@{}}
\hline
Observable&Assignments\\
\hline
Signed use and change, 24 settings & 8,388,608\\
Paired feed, six settings & 1,572,864\\
Two leads and interruptions, 24 settings & 3,145,728\\
Drift and bearing controls, 24 settings & 2,621,440\\
Three powered laws, 12 settings & 1,572,864\\
Complete controller, four periods & 24,576\\
Two mixtures of capacities & 786,432\\
Three site populations & 1,572,864\\
Short formation and change, six settings & 3,145,728\\
Long formation and change, 16 groups & 1,048,576\\
\hline
\end{tabular}
\end{table}

Stock balanced on the sampled paths. In the 117 numerical runs, 427,098,720 initial units and 25,931,739,639 deliveries account for 22,105,727,075 draws, 4,080,332,296 units of overflow, 46,005,287 discarded units and 126,773,701 units of final stock. Acquisition has its own costs. These totals combine several sampling laws and cannot measure natural prevalence.

Including the two groups of 12,288 physical histories, the stock balance across all 119 runs is
\[
\begin{aligned}
 427147872+25931765936
  &=22105756118+4080339755\\
  &\quad +46005287+126812648 .
\end{aligned}
\]
The right side records draws, overflow, discarded units and final stock in that order. The separate physical accounts for calibration, assay work and replenishment use units distinct from these upstream units.
\subsection{Measurements and uncertainty}\label{d:num:N30}

For a path of age $n$, let $N_a$ count successful changes and $N_b$ those accompanied by immediate production. A missed offer counts as a bypass. Possessing the apparatus alone earns no credit. On a given successful edge, the relevant mark is $J$. Use $P$ for the matrix of successful edges after division by the unrestricted per-period factor $R$, $A$ for its marked part and $v_0$ for the start. In the hard stroke model, $R=1$. For a nonnegative price $s$ on an ordinary lower rate constraint $r$, we compute
\begin{equation}
 K_s=e^{-sr}\{P+(e^s-1)A\},\qquad
 M_s(n)=v_0 K_s^n {\bf 1}.
\end{equation}

The prespecified prices approximately minimise the logarithm of the finite spectral radius for the given physical rows. Zero is an admissible price where appropriate. For the unmarked measure $s$ is zero. No sampled trajectory uses the predicted coefficient to determine an outcome. The simulation averages the product of the path likelihood and $\exp[s(N-nr)]$, assigning zero to failed paths. Here $N$ counts the chosen mark. Write $\widehat M_s(n)$ for this sample mean at age $n$. The same assignments at ages $n_0<n_1$ give the estimated scaled cost $\widehat C_B$ and per-period factor $\widehat\lambda_B$ through
\begin{equation}
 \widehat C_B=\frac{B^2}{n_1-n_0}\log\frac{\widehat M_s(n_0)}{\widehat M_s(n_1)},\qquad
 \widehat\lambda_B=R\exp(-\widehat C_B/B^2).
\end{equation}

For the finite comparison, we calculate the same ratio from numerical powers of the finite matrix. The infinite-age benchmark is $-B^2\log \operatorname{spr}(K_s)$ and its factor is $R\operatorname{spr}(K_s)$. The price is supplied to the estimator, so this is a test of the generating function at a specified price. Separate direct counts test the original current requirement. At the singular endpoint, we use the confinement construction below. Table~\ref{num:scale} gives all 84 comparisons and the two observation ages for each.

Unless otherwise specified, $\pm$ denotes one standard error (SE) in the following sections. In Figures~\ref{fig:penalty} and~\ref{d:fig:selected_capacity} the bars extend two SE on either side of the estimate. The 64 batch estimates use paired differences of logarithms and ratios to account for covariance between ages and between the two marks. For the two masses $X_j,Y_j$ in batch $j$, with bars denoting batch means, the batch influence before scaling is $X_j/\bar X-Y_j/\bar Y$. Its sample standard deviation divided by eight gives the SE. We combine standard errors from independent arms in quadrature.

For unweighted survival, stroke tails, feed rates, short-run formation and commissioning, and the three four-success events per controller, we use equal-tail exact binomial intervals. The screening interval has total tail probability $10^{-5}$ with numerical allowance $10^{-10}$. We display the 95\% interval. For all other primary comparisons, including the first-period mark means and population readiness, we display the estimate plus or minus two batch SE. The screening tolerance for these comparisons is $4.5$ SE plus $10^{-8}$, with an additional $5/N$ for weighted survival levels based on $N$ assignments. For long histories, we increase the tolerance of $4.5$ SE by $10^{-7}$ times the finite prediction for a level or by $10^{-7}$ for a slope. These screening rules require no assumption of independence across comparisons.

The 348 primary comparisons, 56 levels at long horizons and 28 slopes at those horizons met the specified tolerances. The 12 extrapolations and the separate endpoint ratio also met their tolerances, which include a finite-size bias allowance. The narrower intervals displayed here exclude the finite prediction in 27 of the 348 primary comparisons. Of these 27 cases, 25 have a nonzero estimated SE. The other two are weighted samples with no observed failure, discussed below. In settings 056, 060 and 064, early supply gives a probability of exactly one. These predictions count as covered because they lie at the interval endpoint. Some mark and service estimates are identical because they use the same observations. Such repeated measurements preclude using the number of misses as a binomial goodness-of-fit statistic. Among comparisons with a positive estimated SE, the largest standardised departure was 3.27 SE. Table~\ref{num:primary} identifies all 27 cases alongside the measurements, their intervals and the corresponding finite predictions.

\subsection{Critical, surplus and deficit cases}
For $B=8,16,32,64$ the ordinary stroke measurements use ages $(65,113)$, $(231,405)$, $(871,1525)$ and $(3380,5915)$, respectively. At correlation one, the age pairs are $(50,100)$, $(162,324)$, $(578,1156)$ and $(2178,4356)$. Each size has 262,144 assignments per correlation up to and including .80 and 524,288 per correlation at .95 and one. Table~\ref{d:tab:N56} compares the zero-correlation paths with both finite benchmarks.
The reflected paths start at full stock. At unit correlation we also track a walk starting at midstock for the confinement comparison. The controller checks each debit before proceeding, rejects the first unaffordable stroke and discards any overflow. At balance, the two values $\pm1$ of signed use are equally likely. For unrestricted changes the finite root is $\cos(\pi/(2B+3))$ and the limiting coefficient is $\pi^2/8=1.233701$. The unmarked arm below is the prespecified zero-correlation arm. 

\begin{table}[htbp]
\caption{Critical storage at zero correlation. The factor and root are per stroke. The last three columns give the sampled and calculated scaled log losses for the observation window and the limiting loss at infinite age.}\label{d:tab:N56}
\centering
\begin{tabular}{@{}lrrrrr@{}}
\hline
$B$&Factor&Root&Estimate $\pm$ SE&Window&Root loss\\
\hline
8 & .9863708 & .9863613 & .87827 $\pm$ .00385 & .87847 & .87888\\
16 & .9959320 & .9959743 & 1.04353 $\pm$ .00388 & 1.03238 & 1.03266\\
32 & .9989019 & .9989009 & 1.12505 $\pm$ .00460 & 1.12586 & 1.12611\\
64 & .9997120 & .9997125 & 1.17964 $\pm$ .00520 & 1.17773 & 1.17796\\
\hline
\end{tabular}
\end{table}
Doubling capacity from 32 to 64 reduced log loss by a factor of \textbf{3.815 $\pm$ .023}. The resulting effective exponent is 1.932 $\pm$ .009, compared with the finite prediction of 1.935. Interpreting 2 as the exact exponent at those two sizes would give a poor prediction. The prespecified linear combination that cancels the first inverse-size correction, $2\widehat C_{64}-\widehat C_{32}$, yields 1.23423 $\pm$ .01138. In all 12 paired comparisons the estimate at 64 lies closer to its predicted coefficient than the estimate at 8. The deterministic calculation at 512 gives 1.22651, still below the limit.

\textbf{Controls.} In the hard surplus process, the probability of a withdrawal is .30. Its loss falls from .008959 at $B=3$ to $3.7413\times10^{-6}$ at $B=12$. For the bearing at $q=.80$, the loss falls from .004081 to $1.8302\times10^{-6}$. Taking $\log(L_9/L_{12})/3$, where $L$ denotes log loss per period, gives .8494 $\pm$ .0068 and .8442 $\pm$ .0064. The finite values are .8480 and .8351. The asymptotic exponents are $\log(.70/.30)=.84730$ and .83437. Observation ages extend to 56,000 to retain sensitivity to small losses. At debit probability .65 with $B=32$ in the hard model, only .003181 of assignments survived 224 periods, versus .003303 predicted. The finite root .95044 remains below the ceiling $2\sqrt{.65\cdot .35}=.95394$ obtained by taking the time limit before the capacity limit. The results support the distinction between exponentially small loss, inverse-square loss at criticality and a permanent deficit.

\subsection{A prescribed rate of change}
Let $Y$ be signed use and $J$ the indicator of change. Table~\ref{d:tab:N73} shows the increase in the coefficient and Table~\ref{d:tab:feed} gives the response to changing the input weights. The latter uses a separate 262,144 paired assignments per correlation.
On each signed stroke, the moving contact is chosen with probability $(1+\rho Y)/2$. It must change the installed bearer and close the instrument on a funded stroke. The incident drive pays the displacement and closing cost separately from the fluctuating reserve. A stay never increments the change count. The signed change $D=2J-1$ has unit variance and $E[YD]=\rho$ on the unrestricted law. The empirical mean cross products over delivered strokes were .000008, .349944, .599991, .800000, .950002 and 1. Mark pricing uses $J$ with centring at 1/2, equivalent to half that price on $D$.

The exact asymptotic calculation uses $b=-k\cot k$ and maximises $\{k^2-(\rho^{-2}-1)b^2\}/2$ between $\pi/2$ and $\pi$, with analytic endpoint limits. At $\rho=1$ the constraint excludes sustained spill. The signed walk confined to an interval of width $B$ has the same exponential factor $\cos(\pi/(B+2))$. The simulation tracks this event between two barriers on every stroke, starting at the midpoint of the stock range. If the full-start reflected process fails, the confined process has already failed. At finite ages, these events need not have the same probability as attaining the half-count threshold from full stock. We therefore compare the raw counts separately.

\begin{table}[htbp]
\caption{Loss coefficients at a change rate of one half. The extrapolation uses sizes 32 and 64.}\label{d:tab:N73}
\centering
\begin{tabular}{@{}lrrrr@{}}
\hline
$\rho$&At $B=64$&Finite window&Extrapolated $\pm$ SE&Limit\\
\hline
0 & 1.1796 & 1.1777 & 1.2342 $\pm$ .0114 & 1.2337\\
.35 & 1.2432 & 1.2409 & 1.2961 $\pm$ .0121 & 1.2998\\
.60 & 1.3947 & 1.3990 & 1.4499 $\pm$ .0164 & 1.4655\\
.80 & 1.7088 & 1.7032 & 1.7840 $\pm$ .0261 & 1.7842\\
.95 & 2.4313 & 2.4142 & 2.5281 $\pm$ .0620 & 2.5292\\
1 & 4.6265 & 4.6420 & 4.8560 $\pm$ .0600 & 4.9348\\
\hline
\end{tabular}
\end{table}

\begin{table}[htbp]
\caption{Change in mean use per unit change in the mean rate.}\label{d:tab:feed}
\centering
\begin{tabular}{@{}lrr@{}}
\hline
$\rho$&Estimated slope $\pm$ SE&Predicted slope\\
\hline
0 & .0011 $\pm$ .0091 & 0\\
.35 & .7129 $\pm$ .0081 & .70\\
.60 & 1.2029 $\pm$ .0071 & 1.20\\
.80 & 1.5956 $\pm$ .0051 & 1.60\\
.95 & 1.9046 $\pm$ .0025 & 1.90\\
1 & 2 exactly & 2\\
\hline
\end{tabular}
\end{table}
Allowing two standard errors on either side of the extrapolated endpoint ratio gives the descriptive range \textbf{3.813--4.056}. The exact finite extrapolation ratio is 3.9903. The fourfold factor is a ratio of leading log losses. It does not imply a fourfold energy requirement. The steep increase between .95 and 1 is predicted without fitting.

At $B=16$, the observed proportions satisfying $N_a\ge n/2$ and surviving were .12285, .09093, .06376, .04134, .02263 and .04325. The corresponding exact probabilities are .12406, .08947, .06359, .04124, .02248 and .04359. The final horizon is 324 instead of 405 because of the singular endpoint protocol. The last two raw proportions therefore refer to different ages. For capacities 8 and 16, an independent recursion groups all counts above the threshold into a single final category. In the feed comparison, rejection sampling from the contact races at two prescribed mark weights gives rates .35 and .65 in expectation. Here $E[Y\mid J]=\rho(2J-1)$ so the finite secant equals the derivative $2\rho$. The endpoint slope holds exactly on each path. The test covers a single fluctuating reserve and the specified sign of current pressure.

\subsection{Inheritance of stock and timing of delivery}
Table~\ref{d:tab:N90} summarises 131,072 assignments per setting. The two-lead experiment keeps one debit and one receipt on opposite leads. Interchanging the leads changes the stock history. Delivering a replacement after a compulsory debit can be too late even when exactly the same number of units arrives. Table~\ref{num:controls} gives the finite factors for each delivery order and for the controls that change the reserve itself.
In every trial, the initial stock plus incoming units equals the sum of draws, spill, discarded units and final stock. The solver follows the sockets when the physical leads exchange roles. A selective cut removes the inherited stock, records the destroyed units as an outflow and loads one new packet. Ordinary service spends one packet and, absent a cut, deposits two with probability .9. In the two forced-recharge cases, an ordinary step without a receipt triggers a compulsory step. Two units arrive either before or after its debit. The timing of this delivery alone determines whether an empty socket can resume service.

\begin{table}[htbp]
\caption{Survival frequencies and finite calculations. The first row compares fixed, random and alternating leads in that order.}\label{d:tab:N90}
\centering
\begin{tabular}{@{}lrrr@{}}
\hline
Experiment&$B$, age&Measured&Finite\\
\hline
Lead order & 32, 266 & 0 / .83842 / 1 & 0 / .84012 / 1\\
Intact & 4, 80 & .99189 & .99182\\
Cut with probability .2 & 4, 80 & .25676 & .25490\\
Intact / cut & 16, 80 & 1 / .25527 & $\approx$1 / .25525\\
Early / late delivery & 16, 80 & 1 / .30164 & 1 / .30122\\
\hline
\end{tabular}
\end{table}
At swap probability .5, the two stocks survive for exactly as long as the labelled walk's range is at most $B$. The finite solver sums enclosing intervals of width $B$ and subtracts adjacent intersections of width $B-1$. For the other arms it propagates the actual stock and dry-step flag. Without a cut, all 1,063 observed failures occurred at $B=4$. We observed 292,711 failures with cuts, none under early replenishment and 274,688 under late replenishment, out of 393,216 assignments in each case. Early replenishment covers every possible prefix. With cut probability .2, a cut followed immediately by a step without a receipt and then an unpaid debit prevents continuation in the unprotected experiment regardless of store size.

For the bearing, $q_f$ is the conditional late receipt probability given offer flag $f$. All results in Table~\ref{d:tab:N102} are normalised by dividing by $R^{48}$. At ordinary offer probability .5 the critical comparison is $q_0 b\ge(1-q_1)v$.

\begin{table}[htbp]
\caption{Survival at age 48 relative to the unconstrained factor. Entries give measurements over 131,072 paths and finite predictions.}\label{d:tab:N102}
\centering
\begin{tabular}{@{}lrrr@{}}
\hline
$(q_0,q_1)$&$B=2$&$B=12$&Regime\\
\hline
(.22, .98) & .97800 / .97744 & 1 / $\approx$1 & Surplus\\
(.98, .22) & .02253 / .02234 & .75816 / .75738 & Deficit\\
(.60, .60) & .14507 / .14493 & .98111 / .98134 & Deficit\\
(.80, .80), purge .12 & .09564 / .09487 & .11573 / .11522 & Loss\\
\hline
\end{tabular}
\end{table}
At offer probability $.5$, the first three timing rules have the same mean supply of .60 per period. Their conditional effects differ sharply. At $B=6$ and $12$, the favourable arm had no missed offers in 131,072 paths at each capacity. The one-sided 95\% upper bound on the probability of any miss is .00002286 per arm. This bounds the mean loss as well. At $B=6$, the exact normalised loss of .000001322 is too small to resolve at this sample size. The zero sample standard errors in these two cases reflect the limits of the sample size. The purge root ratio was .95383 at $B=12$ even with surplus gross supply. The measurements support both the predicted direction of the resource effects and the predicted probabilities at finite capacity. A probability near one at a single age does not establish indefinite service.

\section{The same penalty in three physical models}\label{d:S:transfer}
We compare verified powered returns. The first four-demand experiment in C and X starts from the four commissioned states in Table~\ref{num:commission}, one for each combination of domain and initial sign. Longer histories use the reduced law derived below. In both models, program M leaves a matching setting in place and switches on a high report. An accepted successor retains a protected stable response and meets the new input with a nonzero second slope. Only the eligible route can be released. Old evidence cannot authorise a change by itself. The measured event excludes incorrect admissions.

Write $h_{\rm eval}$ for integrated evaluation hazard, $h_{\rm port}$ for the exposure rate and $t_m$ for the predictor exposure time. Let $d_C$ denote the constructor hazard, $b_f$ the competing loss rate, $\ell$ the load decay rate, $t_{\rm commit}$ the duration of commitment and $k_{\rm slip}$ the slip rate. In the race notation above, $f=F$, $R_j=F(j,1,2)$ for repair rate $j$ and $k_H,k_L$ are the high and low catalytic rates.
The independent integrations use the central values of the retained configuration. Write $J_0=\exp(-\mu T-h_{\rm eval}-h_{\rm port}t_m)$. For C let $S_h=e^{-2d_C}R_{50}R_5 f(k_H,b_f,1)$ and $S_l=e^{-2d_C}R_{50}R_3 f(k_L,b_f,1)$. When the setting matches and is retained, the verified powered weight, including its fair prior, is $J_0S_h/2$.

On reversal, multiply the weight for the retained setting by $e^{-\ell}f(k_H,b_f-\ell,1) f(k_{\rm slip},\ell,1)e^{-\ell t_{\rm commit}}$. The calculation also includes growth, screening, fitting, slope estimation and fresh validation as described below. We obtain $b_C=.999(S_h+S_l)/2$ by choosing an independent passive closing latch with success probability .999. For X let $L=e^{-\mu(T+1)}(1-e^{-10})$. The two verified powered weights each equal $J_0 L(.95)/2$, and the passive probability is $b_X=.999 L/2$. The passive closing probability .999 is an additional setting for this experiment. The installed routing detent changes for the new load and both payments clear. A passive service leaves the complete state fixed. Work associated with a passive stroke is provided via the distinct passive port in Section~\ref{d:sec:scarcity}.

Twice the exponential of the negative signed comparison exponent bounds the probability of an incorrect release. The corresponding bounds for screening, fitting, the slope, validation and the search for an opposite tip all have exponents above 900. Following correct admission, the stable row and any accepted nonzero second column suffice. The next transition probability therefore need not depend on the precise slope. When the setting is mismatched and the report is low, any residual service falls outside the verified turn event. Finite-growth and auxiliary losses on an ordinary powered period are bounded by the validated preparation budgets, including the much looser $e^{-250}$ auxiliary bound.

There are fewer than $10^{26}$ exposure units per call and the ordinary phase lasts less than $3\cdot10^{27}$ at auxiliary rate $10^{-340}$. Even allowing for $10^{60}$ devices over that duration gives a contribution below $10^{-250}$. The hidden-switch exposure is smaller still. Thus $10^{-95}$ per powered step gives a conservative bound for the physical projection before rounding at finite machine precision. This coupling estimate applies to finite paths. Rare events can still occur on an infinite history. A separate numerical approximation occurs in the X proposal for long histories. It uses $T$ in place of $T+1$ in the route exposure. The resulting difference in completion mass is below $10^{-36}$, and the common factor cancels from the conditional choice of sign. The analytical row and the terminal service calculation retain the full exposure.

Under the stationary \textbf{verified-path restriction}, use the fresh sign, covered no-extra-switch branch and actual successful admission. The two retained path weights depend on the relative sign alone by symmetry of opposite tips, latch costs and the exchange lottery. The growth stopping rule depends on the tip, not the other word bits. Signed evidence on a mismatched detent and its opposite swaps the two equal-count arms, preserving the law under simultaneous sign inversion. Rejection at any test terminates the branch. Because the projected marked row mass is constant, the successive powered indicators are independent and identically distributed in this quotient. Thus $v$ is the sum of those two weights, $\omega$ the changed fraction and $V_+=\omega(1-\omega)$.

Under this restriction the two small errors in row mass propagate continuously, with, for example, $|\Delta\omega|\le 4\cdot10^{-95}/.79$. The optimal Robin parameter stays in a compact interval for the reported squared correlations. The value of $v$ follows directly from the kinetics. No row bound is substituted for it. This calculation gives no corresponding estimate for the stationary covariance of an arbitrary reducible union of false admissions. Critical supply refers to the exact equality $q=d$ in the theory. Rounded $q$ and truncation tolerances are assessed only at the tested finite horizons.
For the mechanical bearing, the probabilities of preparation, transit and seating on the correct sign are .96, .95 and .95, respectively. Engagement has probability .96 on a match and .04 otherwise. The new face persists. The powered probability of a \textbf{correct} re-engaged change includes the opposite-load half, giving $.96(.95)^2(.96)/2=.415872$. Successful service with the wrong setting does not qualify as a correct change.

Table~\ref{d:tab:N119} gives the local probabilities before fitting any storage loss. To compare the two marks, let $V_a$ denote the variance of the change indicator. Write $c_a$ and $c_b$ for the covariances of net use with the change indicator and the fresh-change indicator, respectively. With $\sigma^2$ denoting the variance of use, the squared correlation for changes is $\rho_a^2=c_a^2/(\sigma^2V_a)$. A fresh change means a paid change with a new receipt on the same step.
At offer probability $u=.5$, the unrestricted service factor is $R=(1-u)b+uv$ and the share of powered operations is $d=uv/R$. The successful unrestricted offer flag $F$ has probability $d$. Here $A$ is the independent late receipt with $q=d$ at balance. Write $Y=F-A$ for the unconstrained net use and $\omega$ for the changed fraction of powered returns. The dependence on the \emph{relative} sign gives a constant marked row sum. Conditional on a powered return, the change indicator has variance $V_+=\omega(1-\omega)$. Write $r_a,r_b$ for the two reference rates and $C_a,C_b$ for their leading loss coefficients. The single-reserve function $\mathcal K$ then gives
\begin{equation}
 \begin{aligned}
 \sigma^2&=2d(1-d),& r_a&=d\omega,& r_b&=d^2\omega,\\
 V_a&=dV_++d(1-d)\omega^2,& c_a&=d(1-d)\omega,& c_b&=0,\\
 C_a&=d(1-d)\mathcal K(c_a^2/(\sigma^2 V_a)),&
 C_b&=d(1-d)\pi^2/4 .
 \end{aligned}
\end{equation}

At balance $\E F=\E A=d$, so net use $Y=F-A$ has mean zero. A fresh change requires both $F=1$ and $A=1$, hence $Y$ vanishes on that event and its unrestricted covariance with the fresh-change indicator is zero. At finite size only actual paid service can be marked. At empty stock an offer earns passive mass and late supply only, even when unrestricted net use is centred.

\begin{table}[htbp]
\caption{Local probabilities, including the joint mass of paid service with a change. The critical receipt probability is $q=d$.}\label{d:tab:N119}
\centering
\begin{tabular}{@{}lrrrrr@{}}
\hline
Device&$b$&$v$&Change&$R$&$d$\\
\hline
Bearing & .480000 & .833568 & .415872 & .656784 & .634583\\
Catalytic & .408224 & .816972 & .408486 & .612598 & .666809\\
Exchange & .499477 & .949957 & .474978 & .724717 & .655398\\
\hline
\end{tabular}
\end{table}

Tables~\ref{d:tab:local} and~\ref{d:tab:N144} compare predicted currents and moments with first-period data. For either indicator $J$ we estimate covariance by $\overline{YJ}-\bar Y\bar J$. Because $\E Y=0$ at balance, its reported standard error uses the dispersion of the 64 batch means of $YJ-\bar J Y$, divided by eight. The sample size is 131,072 for each combination of model and capacity. For $B=8,16,32,64$, the observation ages for the bearing are $(140,253)$, $(499,904)$, $(1878,3405)$ and $(7288,13210)$. For the catalytic runs, the age pairs are $(146,264)$, $(520,943)$, $(1961,3554)$ and $(7607,13787)$. For X, the age pairs are $(143,260)$, $(512,928)$, $(1929,3496)$ and $(7483,13563)$. Table~\ref{num:commission} gives the commissioning costs for the four starting states used in the direct test.

Table~\ref{d:tab:N150} gives the paired differences. Table~\ref{d:tab:gap} compares extrapolations for each mark with the two distinct limits. The fresh mark loses its covariance with use, so its leading penalty is the ordinary one. Table~\ref{num:extrap} separates the extrapolation from exact calculations at larger capacities. Table~\ref{num:power} uses the same two sampled capacities to estimate how quickly the loss decreases.

\begin{table}[htbp]
\caption{Predicted rates of change and fresh change, variance of use and squared correlation for changes.}\label{d:tab:local}
\centering
\begin{tabular}{@{}lrrrr@{}}
\hline
Device&$r_a$&$r_b$&$\sigma^2$&$\rho_a^2$\\
\hline
Bearing & .316597 & .200907 & .463775 & .133383\\
Catalytic & .333405 & .222317 & .444349 & .124960\\
Exchange & .327699 & .214774 & .451703 & .128143\\
\hline
\end{tabular}
\end{table}

\begin{table}[htbp]
\caption{First-period measurements at $B=64$. Uncertainties are one standard error. The third numerical column compares measured and predicted covariance.}\label{d:tab:N144}
\centering
\begin{tabular}{@{}lrrrr@{}}
\hline
Device&Mean&Second moment&$c_a$&$c_b$\\
\hline
Bearing & .00190 $\pm$ .00185 & .46301 $\pm$ .00138 & .11478 / .11569 & $-.00038$ $\pm$ .00037\\
Catalytic & $-.00182$ $\pm$ .00180 & .44439 $\pm$ .00136 & .11149 / .11109 & .00041 $\pm$ .00040\\
Exchange & .00111 $\pm$ .00152 & .44989 $\pm$ .00139 & .11232 / .11293 & $-.00024$ $\pm$ .00033\\
\hline
\end{tabular}
\end{table}

\begin{table}[htbp]
\caption{Difference $C_a-C_b$ at $B=64$ and limiting difference.}\label{d:tab:N150}
\centering
\begin{tabular}{@{}lrrr@{}}
\hline
Device&Paired gap $\pm$ SE&Finite window&Limit\\
\hline
Bearing & .03312 $\pm$ .00171 & .03129 & .03364\\
Catalytic & .03040 $\pm$ .00168 & .02814 & .03002\\
Exchange & .02760 $\pm$ .00133 & .02933 & .03136\\
\hline
\end{tabular}
\end{table}

\begin{table}[htbp]
\caption{Extrapolation from capacities 32 and 64, one standard error and asymptotic prediction.}\label{d:tab:gap}
\centering
\begin{tabular}{@{}lrr@{}}
\hline
Device&Changes $C_a$&Fresh changes $C_b$\\
\hline
Bearing & .61468 $\pm$ .00734 / .60579 & .57949 $\pm$ .00616 / .57216\\
Catalytic & .57241 $\pm$ .00666 / .57822 & .53839 $\pm$ .00554 / .54819\\
Exchange & .57974 $\pm$ .00725 / .58863 & .55197 $\pm$ .00694 / .55727\\
\hline
\end{tabular}
\end{table}\FloatBarrier
Each of the three paired gaps at $B=64$ exceeds 18 SE. The $B=64$ change factors were .6566927, .6125171 and .7246192 against .6566933, .6125166 and .7246191 from the finite roots. The corresponding change exponents from sizes 32 and 64 were 1.881, 1.919 and 1.930, compared with finite predictions of 1.905, 1.921 and 1.916. At $B=64$ the one-sided price for fresh changes is zero in all three models. The moment estimates for fresh changes and unmarked service therefore coincide. Counting them as independent confirmations would count the same evidence twice.

At $B=16$ the histories used to estimate the moments also give the two threshold counts. After dividing by $R^n$, the probabilities for changes and fresh changes were .09192 and .13281 for the bearing at $n=904$, .08842 and .12632 for C at $n=943$, and .08799 and .12549 for X at $n=928$. The respective finite count recursions give (.09174, .13341), (.08832, .12613) and (.08771, .12573). The two events have different reference frequencies.

\subsection{A direct check over four demands}
Table~\ref{d:tab:N166} checks the reduction over four periods of actual operation. Longer paths in the preceding tables use the reduced transition law.
We fixed 6,144 assignments per starting sign, giving 12,288 per domain. The pooled binomial intervals assume equal success probabilities for the two signs, as in the projected law. With different probabilities by sign, these intervals would be nominal. Each assignment began with commissioned hardware and a paid initial fill of two units. Because the ordinary wet primer supplies only one pellet, this prespecified full-start experiment includes an extra unit in the initial endowment. This study does not estimate the probability of reaching that start. The separate formation experiment below accounts for the primer and every subsequent load.

At each paid opening, the physical controller executes the guarded sequence of observation, update proposal, protected learning, viability checks, admission, movement if required and terminal tests. The same physical individual must return. On a reversal, C requires a handoff to the correct material tip and restoration of the links. X requires the corresponding change in routing and both payments. On a matching draw, the incumbent setting can remain in place. Operation stops at the first failure to meet the verification requirements. A successful passive period preserves the controller. Every newly admitted unit is tracked in order of arrival. Thus four successful periods can include passive service or a retained setting. A receipt, a later expenditure of that unit and a change of mechanism are separate events. The four-period service test imposes no extra opening payment after its last period. We report the counts and uncertainties separately from those for the longer projected histories.

\begin{table}[htbp]
\caption{Four periods from two filled slots. The last three rows compare estimates with predictions per assigned history. Fresh units produced on changes are classified by whether they are used later.}\label{d:tab:N166}
\centering
\begin{tabular}{@{}lrr@{}}
\hline
Event&C&X\\
\hline
Demands attempted & 27,289 & 32,112\\
Powered / returned & 13,401 / 11,012 & 15,642 / 14,825\\
Passive / returned & 13,888 / 5,681 & 16,470 / 8,238\\
Unfunded offers & 215 & 345\\
Failures before four & 10,596 & 9,049\\
Changes & 5,542 & 7,318\\
Fresh / used / left & 3,703 / 891 / 2,812 & 4,730 / 1,216 / 3,514\\
Four returns, with SE & .13770 $\pm$ .00311 / .13491 & .26359 $\pm$ .00397 / .26466\\
Four and a change & .10962 / .10710 & .20361 / .20819\\
Four and a fresh change & .08675 / .08485 & .15796 / .16237\\
\hline
\end{tabular}
\end{table}
The finite probability of four returns is $v_0(RP)^4{\bf 1}$. Subtracting the corresponding probability with the marked edges removed gives the probability of four returns with at least one mark. C made 6,771 actuator updates, of which 5,542 qualified as changes. X made 7,709, of which 7,318 counted. The resource totals include unsuccessful attempts. The observed mean numbers of changes and fresh changes per assigned X path were .59554 and .38493 versus .60974 and .39962, deviations of $-2.25$ and $-2.32$ SE.

\subsection{Reuse of packets produced during a change}\label{num:reuse}

The two-slot stock in Table~\ref{d:tab:N166} is upstream of the work stores. A receipt during a change establishes that a packet arrived. Evidence of reuse requires a later change to spend that packet. Of the 12,288 direct assignments per domain, 1,066 C and 1,941 X histories returned four times with a fresh change. Only 253 C histories and 469 X histories completed four returns with a subsequent change that used such a packet. Even two consecutive qualifying changes need not meet this stronger requirement. Under first-in, first-out spending, the second draws the preceding receipt exactly when the first opened with one packet. Of 463 such adjacent pairs in C and 651 in X, 64 and 106 respectively spent that receipt. These 64 and 106 instances of reuse occurred in 58 and 96 histories, respectively, of which 15 and 14 later failed. In this experiment, C received work from an external source, and the gross balance in X alone could not identify a diverted unit.

For a separate test we used four different states, one from each retained group in Section~\ref{num:fresh}. Each of the 57,344 fresh assignments per domain began with a fair draw of the starting sign and two opening packets. Each demand reached in the experiment used a fresh fair sign, a fair offer and a separate closing lottery. At a funded offer, the controller spends the oldest packet before acting. A successful powered change requires an actual update, fresh admission, service and, in C, the transfer to the new tip. In the absence of a funded offer, a separately supplied passive port pays $10^{40}$ packets and must pass a .999 gate before attempting service with the installed setting. Service failure ends the path. Conditional on physical service, the closing lottery can add one packet. Any excess spills. Its input is a fixed decimal approximation to $d=v/(v+b)$, compared with an integer on a $2^{192}$ grid. We record when each packet enters the store and when it is spent.

The power accounts differ. C begins with $1000K-2$, checks $10^{69}+2K$ before each powered call and keeps its unused work without refill. Capture uses two external packets, one of which dissipates. X receives a new split of $3r_x+b_x$ on each powered call, pays the prefix and any transfer and maintenance, then diverts one unit from the residual high balance on a successful closing lottery. Its exported amount is reduced accordingly. A packet authorises access to an operation whose work must be supplied separately. The bypass and assays have their own supplies. The measured outcome is a matched return on the current demand. In particular, a matched return in X cannot certify a future split.

\begin{table}[htbp]
\caption{Four matched returns in a fresh sample of 57,344 per domain. Each count includes the additional condition shown. The denominator includes all assigned starts. The simultaneous intervals have at least 99\% coverage under the assigned sampling law.}\label{num:reuseTest}
\centering
\begin{tabular}{@{}llrrrr@{}}
\toprule
Domain & Further condition & Count & Predicted & Observed & Interval\\
\midrule
C & None & 7,647 & $.134906$ & $.133353$ & $[.128650\mathord{,}.138156]$\\
C & Change & 6,136 & $.107100$ & $.107003$ & $[.102734\mathord{,}.111379]$\\
C & Receipt on a change & 4,841 & $.084854$ & $.084420$ & $[.080588\mathord{,}.088366]$\\
C & No change & 1,511 & $.027806$ & $.026350$ & $[.024170\mathord{,}.028659]$\\
C & Empty at end & 734 & $.012787$ & $.012800$ & $[.011288\mathord{,}.014445]$\\
C & Packet spent on another change & 1,147 & $.020877$ & $.020002$ & $[.018104\mathord{,}.022031]$\\
\midrule
X & None & 15,117 & $.264656$ & $.263620$ & $[.257495\mathord{,}.269809]$\\
X & Change & 11,886 & $.208194$ & $.207275$ & $[.201650\mathord{,}.212980]$\\
X & Receipt on a change & 9,329 & $.162373$ & $.162685$ & $[.157572\mathord{,}.167890]$\\
X & No change & 3,231 & $.056462$ & $.056344$ & $[.053178\mathord{,}.059631]$\\
X & Empty at end & 1,472 & $.026002$ & $.025670$ & $[.023518\mathord{,}.027951]$\\
X & Packet spent on another change & 2,182 & $.038850$ & $.038051$ & $[.035435\mathord{,}.040793]$\\
\bottomrule
\end{tabular}
\end{table}

The nominal calculation branches over successful powered changes of mass $v_+$, other powered service of mass $v-v_+$ and bypass service of mass $b$, carrying the ordered packet list and event flags. The calculation weights each branch by the offer probabilities and the ideal closing lottery. Failed paths contribute zero. Table~\ref{num:reuseTest} compares twelve outcomes with these predictions. For each unrounded prediction, we tested the hypothesis that the absolute difference is at most $10^{-5}$. The simplified transition law need not satisfy this tolerance. Testing each binomial tail at level $1/2400$ at the corresponding tolerance boundary controls the familywise error rate at .01. None of the counts led to rejection. A union bound gives joint power of at least .975066 when the probabilities are .75 or 1.25 times their nominal values. The intervals are much wider than the tolerance.

C attempted 126,287 periods and X attempted 150,801. The stocks balanced at every step. C began with 114,688 units, captured 51,142, spent 61,759, spilled 14,489 and retained 89,582. The corresponding X counts were 114,688, 71,217, 73,936, 20,021 and 91,948. We verified every inlet draw from its assignment, domain and period. In the 150,726 X periods with a split, the recorded seed field duplicated the residual high stock. We checked the duplicate against the balance and recovered the seed from the assignment. The regenerated sign, offer and 192-bit integer agreed in every case. All assigned trajectories enter the analysis.

A fresh receipt can also restart a depleted store. C opened 2,068 periods with an empty store and X opened 3,307. The bypass restored stock 562 and 1,060 times respectively. A later opening used the bypass packet in 144 C histories and 233 X histories. Of these, 118 and 215 returned, and 54 and 115 changed, respectively. These are descriptive classifications by packet origin. Among paths with four returns, 6,913 in C and 13,645 in X retained a packet. These paths establish conditional access to another opening. The experiment ended before a fifth call.
\section{An atypical first period in the exchange pair}\label{d:exchangecheck}
In the first period of X at $B=8$, the frequency of a change with a fresh receipt was $.21833$, exceeding the prediction of $.21477$ by $3.27$ standard errors. Across the four capacities, the pooled excess reflects both more changes ($.32942$ versus $.32770$) and more receipts conditional on change ($.65841$ versus $.65540$). The bearing also showed a lower first-period change rate than predicted ($.31522$ versus $.31660$, pointwise $p=.0325$). These comparisons are post hoc. An independent sample tests the predicted frequency of fresh changes in X.
The same paths provide a check on each conditional probability. Over all 2,391,670,784 periods in X, the fraction of offers under the proposal law was .655381 versus .655398. The verified change fraction per paid opening was .500022 versus .500000, and the receipt fraction on changes was .655409 versus .655398.

The unrestricted rate of fresh changes reconstructed from those three observed fractions is .214781 $\pm$ .000009. This calculation checks the transition mechanism without counting later opportunities at empty stock as changes. Pooling periods can therefore obscure the first-period excess. Table~\ref{num:pools} reports each denominator separately. It gives the receipt frequency conditional on a change for the first period, later periods and all periods combined.
Under the sampling law, the first-period comparison does not condition on later events. The four groups include every start under that law, regardless of subsequent survival. They exclude the direct four-demand experiment and the formation trials. Let $F$ denote an offer, $M$ a paid, correct change with re-engagement and $A$ the late receipt. Here $M$ is an indicator. The fresh mark is $J_b=MA$. The initial store is full. A debit creates room for the first receipt even at capacity one. No later withdrawal is required for this mark.

\subsection{The probability of a fresh change under the sampling law}
In the exchange calculation, the port hazard is $h=.162518929497774913185688958269414240$. Write $J_0$ for the joint survival factor during holding, evaluation and port use, and $L$ for the common routing factor. At the specified rates,
\[
 J_0=\exp(-10^{-9}-10^{-11}-h\,10^{-10}),\quad
 L=\exp[-10^{-9}(1+10^{-27})](1-e^{-10}).
\] The successful passive and paid masses are
\begin{equation}
 b=.999L/2=.4994773222356063\ldots,\qquad
 v=.95 J_0 L=.9499568681418737\ldots .
\end{equation}

An unrestricted physical offer has probability $u=.5$. The probability of a successful period starting with a full store is $R=(1-u)b+uv=.7247170951887400\ldots$. Conditional on this success, the powered share is therefore
\begin{equation}
 d=\frac{uv}{R}=\frac{.95J_0}{.999/2+.95J_0}
   =.6553984130141665200\ldots .
\end{equation}

The initial sign is fair, so it differs from the installed position with probability one half. For a positive load, the transfer trial succeeds with probability .95. For a negative load, success requires \emph{no transfer}, also with probability .95. Both signs require both obligations to be met, and all other prefix and route factors agree. Rejection leaves the installed state unchanged. The accepted sign is therefore fair. Its relative change probability $\omega=1/2$ is independent of the number of proposals. After the service races, the receipt is drawn independently with probability $q=d$. Consequently
\begin{equation}
 \Pr_{\rm sampled}(J_b=1)=d\,\omega\,q=\frac{d^2}{2}
  =.2147735398907439992360378395\ldots . \label{d:ex:1}
\end{equation}

The unconditioned physical probability of a qualifying change \emph{and} service in period one is $R$ times \eqref{d:ex:1}, about .155650056. Using that as the reference for the first-period measurement would mix two denominators. In later periods, the ordinary proposal weight includes $b/v$ for each missed offer. In the first period no offer can be missed, so this weight is exactly one. Later losses, terminal weights and the stored exponential prices do not affect the count. This argument uses the constant verified row masses in the calculation above, without extending them to any other admission class.
\subsection{Exact probability on the sampling grid}\label{d:num:X40}

To generate a Bernoulli trial, the sampler divides the integer represented by the top 53 bits of a word by $2^{53}$ and compares the result with a binary64 threshold $p$. For a uniform word, the exact success probability is $\lceil 2^{53}p\rceil/2^{53}$. The $d$ cutoff is 5,903,304,097,259,630. The .95 and .05 cutoffs are 8,556,839,292,003,942 and 450,359,962,737,050. They sum to $2^{53}$, so opposite signs have exactly equal acceptance even on the grid.

If the accepted masses per proposal for positive and negative signs are $c_+$ and $c_-$, the probability that the accepted sign is negative is $\sum_{k\ge0}(1-c_+-c_-)^kc_-=c_-/(c_++c_-)$. Common factors, including the route clock, cancel. In both samples, every path starts with fitted orientation $+1$. An accepted negative sign therefore indicates an actual change. The next receipt draw uses a fresh word. If the words are independent, the exact probability of a fresh change at the first decision is
\begin{equation}
 p_0=\frac{5903304097259630^2}{2(2^{53})^2}
 =\frac{8712249816180583773618906934225}{40564819207303340847894502572032}.
\end{equation}

The difference from \eqref{d:ex:1} is $3.2644\times10^{-17}$. The analytic calculation uses the specified decimal kinetic rates independently of the simulation outputs.
\subsection{Independent calculation of the first-period counts}
In addition to $MA$ and $M$, the six sums include $Y=F-A$, $Y^2$, $MY$ and $MAY$. Since $M\le F$, $MA=M-MY$ and $MAY=0$. Both identities hold in all 256 batches of the multi-period sample.
An independent integer calculation reconstructs the first offer, accepted sign and late receipt of each path from the recorded batch seed. It shares no functions with the path sampler. It advances all generator coordinates simultaneously from the preceding state and applies the integer thresholds. The stock and rejection decisions on each path determine the starting position of the next. Each subsequent period consumes an offer and receipt, and an affordable offer consumes a variable number of proposal words. The calculation excludes later continuation probabilities and revision counts and ends at the first decision of the last path. It contributes no additional observations.

All six first-period sums agree in all 256 batches, giving 1,536 exact agreements.

Table~\ref{d:tab:X74} shows that all four observed frequencies exceed the prediction.

\begin{table}[htbp]
\caption{First-period exchange counts in the multi-period sample. Each capacity has 131,072 starts.}\label{d:tab:X74}
\centering
\begin{tabular}{@{}lrrrr@{}}
\hline
$B$&Offers&Changes&Fresh changes&Fresh fraction\\
\hline
8 & 86,236 & 43,459 & 28,617 & .21833038\\
16 & 86,020 & 43,110 & 28,388 & .21658325\\
32 & 85,947 & 43,069 & 28,407 & .21672821\\
64 & 86,093 & 43,073 & 28,303 & .21593475\\
\textbf{Total} & \textbf{344,296} & \textbf{172,711} & \textbf{113,715} & \textbf{.21689415}\\
\hline
\end{tabular}
\end{table}
The multi-period sample contained 1,111.81 more fresh changes than the expected 112,603.19, a difference of 3.739 standard deviations under the null hypothesis. The exact pointwise two-sided binomial $p$-value is .000187995. The 95\% interval for the fresh-change probability, $[.21577919,.21801224]$, excludes the prediction. This pooled comparison is post hoc. The pointwise probability makes no adjustment for selection and does not measure the probability of an implementation error.

Table~\ref{d:tab:X93} separates the contributions to the excess in the order of the three events. For $N$ starts, write $f,m,z$ for the observed numbers of offers, changes and fresh changes. Let $d$ here denote the grid offer probability. The excess in the final count decomposes exactly as follows.
\begin{equation}
 z-Nd^2/2 =
 (f-Nd)d/2 + (m-f/2)d + (z-md).
\end{equation}

\begin{table}[htbp]
\caption{Contributions to the excess number of fresh changes. The three terms use overlapping sets of observations.}\label{d:tab:X93}
\centering
\begin{tabular}{@{}lrrr@{}}
\hline
Event&Conditional rate&Predicted&Contribution\\
\hline
Offer per assigned start & .65669250 & .65539841 & +222.34\\
Actual change per offer & .50163522 & .50000000 & +368.99\\
New receipt per change & .65841203 & .65539841 & +520.48\\
\textbf{Sum} &  &  & \textbf{+1,111.81}\\
\hline
\end{tabular}
\end{table}
These are nested counts, so the three contributions should not be treated as independent tests. All three deviations went in the same direction. In particular, the receipt draw alone cannot account for the excess. Across all first periods there were 344,420 receipts. Of these, 118,082 occurred without an offer and 112,623 on a paid stay. Neither class contributed to the count of fresh changes. The other 113,715 accompanied actual changes. Each first observation was retained even if the path was subsequently lost.

\subsection{Independent test of the first decision}
The independent sample differs in size from the multi-period sample. Both use the same parameters, initial fill, sign, algorithm, event definition and denominator rule. In the independent sample each trajectory ends at the first decision. Neither that decision nor its score depends on the later horizon. Table~\ref{d:tab:X128} gives the counts. The pooled estimate lies below the prediction and much closer to it than the estimate from the multi-period sample.
Table~\ref{d:tab:X107} distinguishes the two sets of streams. The final ages apply only to the multi-period sample.

\begin{table}[htbp]
\caption{Seeds for both exchange samples by capacity. Final age refers to the multi-period sample.}\label{d:tab:X107}
\centering
\begin{tabular}{@{}rrrr@{}}
\hline
$B$ & Multi-period seed & First-decision seed & Final age\\
\hline
8 & 10286089820579864055 & 13624402483628171686 & 260\\
16 & 7233974118127336164 & 781340854520422585 & 928\\
32 & 7180550603680211912 & 4940862526044083124 & 3,496\\
64 & 5263965692966539183 & 1199618481516600394 & 13,563\\
\hline
\end{tabular}
\end{table}

All 380 batch seeds for the independent sample are distinct from the multi-period seeds. The overlap test covers all 256 multi-period streams and all 380 first-decision streams. Each X period uses two unconditional words plus at most four words per proposal. Early rejection can only reduce the number of words used. The sum of the bounds covers 11,347,718,320 word positions, including the long suffixes in the multi-period sample.

\textbf{Overlap of generator states.} Let $T$ be the transition of the four-word state, independent of the output scrambler. $T$ is invertible. For previous coordinates $a,b,c,d$, the bitwise exclusive OR of the new second and third coordinates is $b\oplus(b\ll17)$. This operation can be inverted from low to high bits. Reversing the rotation of the fourth coordinate gives $d\oplus b$, from which we recover $d$, $a$ and $c$ in sequence. Thus an overlap implies that one starting state lies at a nonnegative shift $k$ along another stream, including possible self-recurrence at positive $k$.

Using stride $s=2048$, we stored the full states $T^i x$ over the range $0\le i<s$ for each starting state $x$ and verified their uniqueness. We tested $T^{js}x$ for every stream up to its rounded-up word bound. If $T^k x=y$ with $k>0$, choosing $j=\lceil k/s\rceil$ would yield the stored state $T^{js-k}y$. Zero shift is covered by uniqueness of the starting states. We constructed the jump from the 256 basis vectors of the linear transition over binary coordinates. For each seed we compared all four state words after the first jump with those obtained by explicit stepping. Among 1,302,528 stored states and 5,541,099 jump checks, we found no repeated states.

This rules out stream reuse in the checked intervals. It does not certify independence of all outputs of a deterministic generator.

\noindent\textbf{Sample size.} The estimate from the multi-period sample differed from the prediction by $\Delta=.0021206098895294$. The design required an equal-tail 99\% Clopper--Pearson interval containing $p_0$ and lying strictly inside $(p_0-\Delta,p_0+\Delta)$. The prespecified sample size calculation enumerates equal allocations across capacities in batches of 2,048 trials, matching the multi-period batch size. The design required at least .95 probability of the combined outcome at $p_0$ and at least .95 probability of excluding $p_0$ at either displaced value. The smallest allocation was \textbf{95 batches per capacity}, totalling 778,240 starts. The best smaller allocation achieved only .949402 on the weaker of these criteria. For the chosen allocation, the probabilities were .952192 under the sampling law and .976531 and .975618 at the displaced values.

The two samples are analysed separately. The prespecified count ranges are 166,213--168,079 for including the prediction and \textbf{166,426--167,859} for meeting \textbf{both} conditions.

\begin{table}[htbp]
\caption{Independent initial decisions. There are 95 batches of 2,048 starts per capacity.}\label{d:tab:X128}
\centering
\begin{tabular}{@{}lrrrrr@{}}
\hline
$B$&Assigned&Offers&Changes&Fresh&Fresh fraction\\
\hline
8 & 194,560 & 127,086 & 63,753 & 41,723 & .21444799\\
16 & 194,560 & 127,710 & 63,898 & 41,977 & .21575350\\
32 & 194,560 & 127,483 & 63,821 & 41,760 & .21463816\\
64 & 194,560 & 127,311 & 63,495 & 41,428 & .21293174\\
\textbf{Total} & \textbf{778,240} & \textbf{509,590} & \textbf{254,967} & \textbf{166,888} & \textbf{.21444285}\\
\hline
\end{tabular}
\end{table}
The pooled estimate in the independent sample differed from the prediction by $-.00033069$, or $-.7104$ standard deviations under the null hypothesis. The pointwise exact binomial $p$-value was .478079. The 99\% interval $[.21324554,.21564364]$, rounded to eight decimals, lies strictly inside $[.21265293,.21689415]$ and includes $.21477354$. Both prespecified conditions hold. The measured offer rate, change rate given an offer and receipt rate given a change were .65479801, .50033753 and .65454745. 

For $k$ successes in $N$ trials, the lower limit is the $\alpha/2$ quantile of $\mathrm{Beta}(k,N-k+1)$ for $k>0$, and the upper limit is the $1-\alpha/2$ quantile of $\mathrm{Beta}(k+1,N-k)$ for $k<N$. The lower limit is zero at $k=0$ and the upper limit is one at $k=N$. Both limits, evaluated before rounding with $\alpha=.01$, determine the acceptance ranges.
A further independent calculation assigns unit mass to the binomial mode, applies the ratios of adjacent masses in both directions in 60-decimal arithmetic and normalises the result. On either side of the mode, each omitted weight is at most $10^{-45}$. There are fewer than $8\times10^5$ terms on each side, and the normalising denominator is at least one. For each lower endpoint it checks $\Pr(X\ge k)=\alpha/2$, and for each upper endpoint $\Pr(X\le k)=\alpha/2$. The largest tail residual over 48 endpoints was $5.09\times10^{-13}$. The same recurrence confirms the two-sided mass-ordering p-values, integer boundaries and detection powers without the interval routine.

\noindent\textit{Interpretation.}  In the multi-period sample, the first-period rate $.21689415$ had an exact 99\% interval of $[.21542966,.21836378]$, rounded to eight decimal places. The post hoc pointwise two-sided $p$-value is $.000188$ to six decimal places. The independent sample is consistent with sampling variation as an explanation for the excess.
The excess in the multi-period sample is statistically unusual. The independent sample alone gives little evidence about the cause of that excess. The interpretation also rests on the independent derivation of the transition probability, the exact reconstruction of the first decisions and the absence of overlap in the tested generator states. Smaller systematic errors or undetected dependence remain possible.

\section{Formation costs, size selection and time averages}\label{d:S:sizes}

Sampling a site before assembly introduces two effects absent from comparisons conditional on an installed device. Larger stores may be harder to build, and a device that rarely forms may still occupy a site for a long time. We examine how these effects change the distribution of sizes among survivors and the share of time each design spends in service.
\subsection{The distribution of stores among surviving devices}
Let $\kappa$ denote the formation parameter. We use $(\kappa,M)=(.07,512)$ at balance and $(.55,128)$ in surplus, with $M$ the largest admitted size. The two samples contain 524,288 and 262,144 assignments, respectively.
Each attempt incurs the cost of occupying and loading successive pockets. The probability of stopping at size $B$ is $(1-p)p^B$, where $p=e^{-\kappa}$. The probability of successful capping is .80 and that of successful commissioning is .88. Zero size, defects, failed commissioning and oversize attempts contribute zero to the admitted mass. The hard store spends a packet with probability .50 at critical balance and .38 in surplus. A supply stroke seats the alternate holder, closes and supplies a packet, even when the packet subsequently spills.

The two importance sampling proposals continue with probabilities $p'=.988$ at balance and $p'=.96$ in surplus. For a size $B$ within the cap, the likelihood ratio is $(p/p')^B(1-p)/(1-p')$. The stop type and subsequent transitions are unchanged. The oversize class has tail likelihood $(p/p')^{M+1}$ and no qualifying outcome. We multiply the indicator by these factors for \textbf{all assignments}, without dividing by the sum of the weights for successful assignments. The exact benchmark sums the product of $.80(.88)(1-p)p^B$ and the survival probability of the reflected stock process over all sizes $B$ from 1 to $M$. The histograms retain each contribution. Theorem~\ref{th:mix} gives the leading sizes
\begin{equation}
 b_n=(\pi^2 n/(4\kappa))^{1/3}\quad\text{and}\quad
 b_n=\log(n)/\log(.62/.38).
\end{equation}

After removing the common service factor, the corresponding leading terms in the negative log masses are $1.5\kappa b_n$ and $\kappa b_n$. These concentration scales need not equal the exact expectations at finite age.

\begin{figure}[htbp]
\centering
\includegraphics[width=1\linewidth]{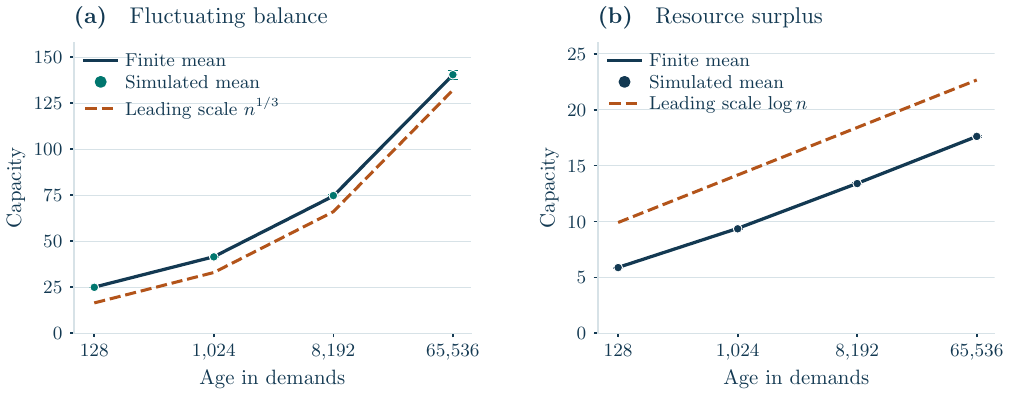}
\caption{Mean capacity among the surviving histories. Points show weighted samples, solid lines the finite means and dashed lines the predicted scales. Ages are spaced by factors of eight.}\label{d:fig:selected_capacity}
\end{figure}

Table~\ref{d:tab:N206} gives both the sizes among survivors and the joint mass of entry and survival. The effective sample size is smallest at the final age under critical balance. Figure~\ref{d:fig:selected_capacity} shows why a leading scale can still give a poor finite-age prediction. Table~\ref{num:mix} gives the corresponding finite prediction for the proportion within 25\% of the leading size, together with the cost of survival at each age.

\begin{table}[htbp]
\caption{Size conditional on survival and unconditional mass. The sample mean is followed by one standard error, the finite mean and the leading scale. The Band column gives the measured fraction within 25\% of that scale. The Mass column gives the weighted estimate and the finite prediction. ESS is the effective number of weighted survivors.}\label{d:tab:N206}\label{d:tab:weighted}
\centering\small\setlength{\tabcolsep}{3.4pt}
\begin{tabular}{@{}lrrrrrrr@{}}
\hline
Law & Age & Mean $\pm$ SE & Finite & Scale & Band & Mass & ESS\\
\hline
Critical & 128 & 25.00 $\pm$ .04 & 25.09 & 16.52 & .305 & .30225 / .29989 & 92,622\\
Critical & 1,024 & 41.55 $\pm$ .08 & 41.62 & 33.05 & .457 & .07249 / .07237 & 52,499\\
Critical & 8,192 & 74.87 $\pm$ .20 & 74.61 & 66.10 & .618 & .003036 / .003063 & 12,498\\
Critical & 65,536 & 140.55 $\pm$ 1.19 & 140.49 & 132.19 & .804 & $(4.019/4.084)\,10^{-6}$ & 546\\
Surplus & 128 & 5.88 $\pm$ .02 & 5.89 & 9.91 & .179 & .04109 / .04096 & 12,992\\
Surplus & 1,024 & 9.35 $\pm$ .03 & 9.38 & 14.16 & .251 & .005452 / .005370 & 9,526\\
Surplus & 8,192 & 13.39 $\pm$ .03 & 13.41 & 18.41 & .416 & .0005683 / .0005637 & 7,527\\
Surplus & 65,536 & 17.61 $\pm$ .03 & 17.61 & 22.65 & .634 & $(5.433/5.544)\,10^{-5}$ & 6,128\\
\hline
\end{tabular}
\end{table}

In the proposal samples, 1,051 and 1,436 preparations exceeded their caps. The true excluded masses before cap acceptance are $2.54\times10^{-16}$ and $1.54\times10^{-31}$. The weighted estimates of formation mass were .74736 and .45884, compared with predictions of .74592 and .46156. The weighted estimates of commissioned mass were .65854 $\pm$ .00185 and .40348 $\pm$ .00243 against .65641 and .40617. The denominator of the conditional mean is the mass of devices admitted and still surviving. For survivor weights $w$, the effective sample size is $(\sum w)^2/\sum w^2$. At age 65,536 in the critical regime, 16,449 devices survived under the proposal law, but the effective sample size was only 546.

The ratio of the mean to its leading scale fell from 1.51 to 1.06 at critical balance and rose from .59 to .78 in surplus. At the final age the log costs were 12.425 and 9.821 against leading terms 13.880 and 12.460. The measurements support the predicted finite means, the increase in concentration and the directions of growth. The surplus leading term remains a poor numerical approximation at these ages. Every observed surviving history in the size experiment met the weak positive count threshold of one replacement per 16 demands. For the illustrative log advantage of .009, the measured masses give log odds, before the additional entry disadvantage $T_0$, of $-.045$ and $-2.040$ at age 128 and 6.592 and 4.004 at age 1,024. This calculation involves no simulation of a separate rival. The sharp moving-age boundary as $T_0\to\infty$ remains untested.
\subsection{Current measured over all founding attempts}\label{d:num:N221}

The bearing has two links, giving four required contacts. The offer probability after conditioning on unrestricted service is .634583. For age $n$ and capacity $B$, each contact fills with probability $p_n=1-\exp[-2.4\exp(-.04\,n/B^2)]$. Two locks, the aligned sign imprint, a wet primer and the additional paid fills give the entry probability
\begin{equation}
 a(n,B)=p_n^4(.96)^2(.457)(.93)(.9995)^{B-1}.
\end{equation}

The imprint factor comes from $(.95\cdot .96+.05\cdot .04)/2$. Only the specified aligned class contributes to the joint numerator. Inverted outcomes remain in the denominator of all attempts. At fixed $B$ the entry contribution to the scaled loss tends to .16 as $n$ grows. The two predicted leading joint prices are .765795 and .732159. This is the single-class case of Corollary~\ref{cor:formedcurrent}.

\noindent\textbf{Short test with direct deposition.} Of 3,145,728 founding assignments, 1,804,055 resulted in formation and 763,509 in aligned entry. At $B=16$ and age 828, the 524,288 attempts yielded 287,422 formed devices and 121,263 commissioned devices. Conditional on commissioning, the two measured probabilities of survival while meeting the respective count thresholds, divided by $R^{828}$, were .10536 and .14887. With \emph{every assigned attempt} in the denominator, the respective masses were .024368 $\pm$ .000192 and .034433 $\pm$ .000227, versus .024636 and .034583 predicted. For all six cohorts, we recorded formation and admission separately, together with the conditional and joint measurements.

\textbf{Longer histories.} For $B=4,8,16,32$ we used paired ages $64B^2,128B^2$, with one cohort of 262,144 proposals per size. Of 1,048,576 proposals, 395,838 formed layouts and 167,218 gained admission. A pattern with $k$ contacts has likelihood $(p_n/.8)^k((1-p_n)/.2)^{4-k}$. Entry requires all four contacts. In the operating chain, write $p_e$ for the probability of an edge from stock $j$ to $l$ in the normalised kernel. The proposal probability is $p_e H(l)/Z(j)$, where $Z(j)$ is the sum of the numerators over outgoing edges. For $r_0=b/v$ and successful offer probability $d$ the guide is
\[
  H(i)=\sin\!\left(\frac{\pi(i+\zeta)}{2(B+.5+\zeta)}\right),\qquad
  \zeta=\frac{(1-d+d r_0)q}{d(1-r_0)}.
\]
Multiplying by $Z(j)/H(l)$ restores the edge probability including the cost of a missed offer. Physical service conditional on the edge is drawn independently of the guide. The same formation observations enter both ages. Whenever the shared entry count is positive, it cancels exactly, leaving the entry slope
\[
 \frac{4}{64}\log\frac{p_{64B^2}}{p_{128B^2}}\simeq .154739 .
\]
Its sampling error is zero, so this value supplies no independent evidence for the limit $.16$. With no entries the empirical ratio would be undefined.

Table~\ref{d:tab:N237} compares two requirements for each mark at the same ages. The window requires $|N-nr|\le.5\sqrt n$ and the threshold requires $N\ge nr$, where $N$ counts occurrences of the mark and $r$ is its reference frequency. To calculate the slope, we remove the common service factor $R^n$ at each age and divide the log ratio of the early to the late joint mass by 64. Table~\ref{num:long} gives both masses for every event. Table~\ref{num:prices} compares the resulting slopes with their finite and limiting predictions.

\begin{table}[htbp]
\caption{Slopes estimated from the same formation sample. In each column the estimate precedes the finite prediction. The window estimate includes one standard error.}\label{d:tab:N237}\label{d:tab:thresholds}
\centering
\begin{tabular}{@{}rcrr@{}}
\hline
$B$ & Mark & Window, estimate $\pm$ SE / finite & Threshold, estimate / finite\\
\hline
4 & $a$ & .41450 $\pm$ .00019 / .41463 & .42603 / .42509\\
4 & $b$ & .40080 $\pm$ .00006 / .40087 & .40212 / .40228\\
8 & $a$ & .52553 $\pm$ .00026 / .52556 & .53750 / .53641\\
8 & $b$ & .50853 $\pm$ .00006 / .50849 & .50892 / .50877\\
16 & $a$ & .61596 $\pm$ .00025 / .61560 & .62643 / .62745\\
16 & $b$ & .59662 $\pm$ .00006 / .59664 & .59664 / .59652\\
32 & $a$ & .67688 $\pm$ .00036 / .67659 & .69163 / .68900\\
32 & $b$ & .65526 $\pm$ .00007 / .65515 & .65513 / .65497\\
\hline
\end{tabular}
\end{table}
At $B=32$ and $n=131{,}072$ the weighted entry estimate was $1.5765\times10^{-8}$ against $1.5858\times10^{-8}$. For window (a), the estimated joint mass was $1.5878\times10^{-37}$ with a relative standard error of 2.30\%, compared with the prediction of $1.6313\times10^{-37}$. The effective sample size was 1,812. For window (b), the estimate was $2.3765\times10^{-36}$ with a relative standard error of .55\%, compared with the prediction of $2.4140\times10^{-36}$. The effective sample size was 27,872. For the rarer outcome at the lower threshold for (a), the estimate was $8.0153\times10^{-39}$ with a relative standard error of 10.57\%, compared with the prediction of $9.4895\times10^{-39}$. The actual log probability is the log of the reported mass plus $n\log(.656784)$. Formation itself needs no such factor.

We can compare the measured changes in the weighted joint masses with the finite predictions. For formation alone, a positive shared formation count again cancels exactly. The joint masses also depend on the sampled operating histories. The finite sequence of windows cannot determine the ordered limit in which age first tends to infinity at fixed $B$, the current tolerance then shrinks and only then does capacity increase. Nor can it resolve competition among unobserved classes.

\subsection{Occupied prevalence}\label{d:num:N248}

Each of three site experiments uses 524,288 fresh attempts, four potential sites at dose 1.1, the paid aligned or inverted imprint, two slots for a successful access, external retention .99 and two vacant periods per cycle. Service at the first site together with the imprint can initiate a passive lifetime even if commissioning fails. Inverted devices operate with their own lower success probabilities. The experiment counts the final failed period, includes empty attempts and accounts for time spent vacant. The independent benchmark sums the resolvent of each operating block and then weights the result by the actual entry probability.

Table~\ref{d:tab:N252} separates the entry probability from the subsequent duration. The benchmark uses Theorem~\ref{d:th:pop}. These are renewal averages with common clearing times.

\begin{table}[htbp]
\caption{Aligned entry, mean aligned tenure in periods, fraction of time occupied and aligned share of occupied time. Each pair gives the estimate and the finite reference value.}\label{d:tab:N252}
\centering
\begin{tabular}{@{}lrrrr@{}}
\hline
$q$&Entry&Tenure&Occupied&Aligned share\\
\hline
.30 & .07721 / .07759 & 2.705 / 2.700 & .25762 / .25745 & .30093 / .30209\\
.70 & .07697 / .07759 & 2.834 / 2.824 & .26083 / .26010 & .30906 / .31168\\
.95 & .07800 / .07759 & 2.845 / 2.858 & .26075 / .26081 & .31456 / .31421\\
\hline
\end{tabular}
\end{table}
As $q$ increased from .30 to .95, the estimated change in aligned share was .01363 $\pm$ .00187. The last two estimates of total occupancy are indistinguishable at this precision. Of the 1,103,748 operating periods, 584,311 were supported and 519,437 ended in failure. There were 5,849 subsequent clearances by wear. Under the independent retention ceiling of .99, the probability that a given entrant occupies the site indefinitely is zero. Formation, conditional service, continued access and occupied prevalence answer different questions. These data do not compare a full instrument's active duration with a rival's total occupation. That comparison requires Corollary~\ref{d:cor:tenure}.

\subsection{Accuracy of the finite comparisons}
We checked the fixed-price radii by evaluating the signs of the leading determinants above and below the tridiagonal root in 58-decimal arithmetic, using the actual floating-point entries. The radius interval has half-width $10^{-13}$, corresponding to an error of less than $4.11\times10^{-10}$ in the reported scaled loss through $B=64$. We also located the stationary prices by bisection using the derivative of the symmetric tridiagonal eigenvalue. The largest absolute difference from an assigned price was $2.85\times10^{-8}$ to three significant figures. The corresponding comparison of the scaled log losses gave a maximum absolute difference below $9.38\times10^{-13}$. The roots at $B=128,256,512$ are numerical calculations only. The physical integration, Robin calculation and deterministic matrix model use different routines from the path simulator.

In particular, for a tridiagonal matrix made symmetric by a positive diagonal similarity, elimination at a candidate eigenvalue above the spectrum gives positive pivots. A sign change in the last pivot brackets the largest eigenvalue provided all earlier pivots remain positive. A derivative calculation locates a candidate minimiser. For an interior minimum we enclose the log radius there and on either side. When the central value lies strictly below both neighbours, convexity confines the minimum to that interval. Extrapolating the two secants across the centre gives lower bounds on the opposite halves. With the prescribed finite inputs, this enclosure puts each of the 29 positive assigned prices within $2.856\times10^{-8}$ of a minimiser and bounds the scaled objective gap by $3.08\times10^{-13}$. This bound concerns the exact objective at those inputs. The numerical difference above also includes rounding in the two evaluations.

To benchmark counts over long histories, we evaluated the count generating function at $m$ roots of unity and inverted it modulo $m$, using a count range centred on the target. For a count $K$ outside the interval, each outward finite tilt $t$ bounds its tail at $j$ by $e^{-tj}E[e^{tK}\mid\text{survival}]$. The sum of both bounds was below $1.3\times10^{-37}$. The magnitude of the accumulated negative numerical probability never exceeded $6.1\times10^{-12}$. We checked the lower thresholds against the full count recursion at $B=4$. For the finite size mixtures, we used a separate symmetric birth-death expansion and checked it against direct calculations of small matrix powers. These independent calculations check numerical agreement but do not formally bound the rounding error in every operation. Monte Carlo error, small weighted samples and finite size dominate the observed differences.

A second calculation of the threshold probability tracks the nonnegative mass at each state and accumulated count. Each transition moves this mass to the next state and increments the count by the amount associated with the edge. For a lower threshold, counts may be merged once they have passed it. Keeping the two boundaries of a count window distinct avoids aliasing. This positive recursion reproduces the reported probabilities for long histories to the displayed precision.

\section{Comparison across settings}\label{d:details:conditions}
The difference between prediction and observation can depend on which starts enter the estimate. Table~\ref{d:tab:diagnosticgroups} groups the estimates by the probability law used to compute each reference value. With unrounded endpoints, 27 of the 348 intervals exclude the corresponding finite predictions. For the three deterministic early deliveries, the exact probability is one. Two of the exclusions have zero estimated standard error because the weighted samples contain no failures (Section~\ref{d:S:loss}). All 348 comparisons met the separate screening tolerances. The rows share observations, so the counts cannot be treated as independent trials.

\begin{table}[htbp]
\caption{Finite predictions outside the unrounded intervals. The column headed \emph{Zero} counts exclusions with zero estimated standard error. The last column gives the largest absolute difference in standard errors among comparisons with positive estimated error.}\label{d:tab:diagnosticgroups}
\centering
\begin{tabular}{@{}lrrrr@{}}
\hline
Group & Comparisons & Outside & Zero & Maximum\\
\hline
Stroke and feed & 78 & 6 & 0 & 2.87\\
Device and moments & 132 & 10 & 0 & 3.27\\
Timing and reserves & 56 & 6 & 2 & 2.50\\
Entry, size and paid trials & 82 & 5 & 0 & 2.47\\
\hline
\end{tabular}
\end{table}

Table~\ref{d:tab:entryjoint} shows how the estimates change when the population varies but the histories remain fixed. Each setting has 524,288 assignments. Both marks use the same initial assignments. A turn counts towards $a$, whereas $b$ also requires a fresh receipt. The conditional estimates use only ready starts. The joint estimates include failed entries with the original probability weights. We normalise both sets of probabilities by the common service factor $R^n$, where $R=.656784$ and $n$ is the age. At capacity four and age 21, the normalised mass meeting the turn threshold falls from about $.40$ to $.10$ when entry must also be paid. A conditional test alone would miss most of this cost. Table~\ref{num:joint} gives the corresponding conditional and joint estimates for each mark.

\begin{table}[htbp]
\caption{Entry and later changes in the bearing. The two rows in each pair share the same formation and readiness counts. The first pair of columns conditions on readiness and the second includes entry. Both report masses relative to $R^n$. The final column gives $10^4$ times the joint standard error.}\label{d:tab:entryjoint}
\centering\small\setlength{\tabcolsep}{3.4pt}
\begin{tabular}{@{}rrrrcrrrrr@{}}
\hline
$B$ & Age & Formed & Ready & Mark & Cond. & Finite & Joint & Finite & SE\\
\hline
4 & 21 & 313,402 & 133,044 & $a$ & .40435 & .40407 & .10261 & .10251 & 3.769\\
 &  &  &  & $b$ & .35606 & .35526 & .09036 & .09012 & 3.648\\
4 & 52 & 287,121 & 121,907 & $a$ & .20244 & .20166 & .04707 & .04696 & 2.700\\
 &  &  &  & $b$ & .25120 & .24983 & .05841 & .05818 & 2.886\\
8 & 83 & 313,831 & 132,720 & $a$ & .32744 & .32606 & .08289 & .08261 & 3.549\\
 &  &  &  & $b$ & .39821 & .39526 & .10081 & .10014 & 4.028\\
8 & 207 & 288,154 & 121,832 & $a$ & .14750 & .14747 & .03428 & .03430 & 2.279\\
 &  &  &  & $b$ & .19627 & .19594 & .04561 & .04558 & 2.531\\
16 & 331 & 314,125 & 132,743 & $a$ & .31897 & .31869 & .08076 & .08043 & 3.511\\
 &  &  &  & $b$ & .35235 & .35252 & .08921 & .08897 & 3.823\\
16 & 828 & 287,422 & 121,263 & $a$ & .10536 & .10634 & .02437 & .02464 & 1.918\\
 &  &  &  & $b$ & .14887 & .14928 & .03443 & .03458 & 2.270\\
\hline
\end{tabular}
\end{table}

The comparisons in Part~\ref{part:tables} use the sampling unit of each experiment. In particular, a cohort followed for several periods contributes one set of initial assignments, even when several outcomes are measured.

In a row of $N$ assignments, let $k$ count a particular binary outcome. For $\hat p=k/N$ and $z=\Phi^{-1}(.975)$, where $\Phi$ is the standard normal distribution function, the Wilson limits are
\[
 \frac{\hat p+z^2/(2N)\ \pm\ z\sqrt{\hat p(1-\hat p)/N+z^2/(4N^2)}}{1+z^2/N}.
\]
These pointwise limits describe the individual margins. The prespecified reliability tests use separate exact bounds.

\FloatBarrier

\section{Direct measurements on a common calendar}\label{num:stroke}

To test for a change in exponent without assuming that time scales with squared capacity, we used a common observation calendar at all capacities. The store starts full. Each debit removes one unit and each credit offers one unit. The first unfunded debit terminates the history. A credit offered at capacity spills. An independent uniform digit $U\in\{0,\ldots,7\}$ operates a contact. Given the fair sign $Y$ of use, the contact displaces a bearing if $U<4+rY$, for $r=0,2,3,4$. A completed displacement installs the opposite orientation. Hence $\rho=r/4$. The stroke supplies actuation and the modelled apparatus survives each delivered stroke. All four contacts share the same requests and digits, so their outputs are paired.

The calendar contains each power of two from 4 to 16,384 and each intervening midpoint. A stock recursion at each capacity fixes the observation ages in advance by identifying the last ages at which survival probability was at least $.80,.62,.45,.28,.14,.03$. Counting each repeated age once gave 51 readouts. We estimated the slope using the ages corresponding to .28 and .03. The observation ages thus reflect finite survival probabilities without presupposing a scaling exponent. The survival estimates include all 25 calendar dates, even those with no surviving paths.

For an event with probability $p(t)$ at age $t$, put
\[
  D_B=\frac{\log[p(t_1)/p(t_2)]}{t_2-t_1},\qquad
  S_B=B^2D_B,\qquad
  \gamma_B=\log_2(D_B/D_{2B}).
\]
The ratio defining $\gamma_B$ uses unscaled slopes. Multiplication by $B^2$ in $S_B$ serves only to compare the slopes with the proposed scaling law. The survival event and every marked event use all assigned starts. With replacement count $k$, the primary events at the 51 readouts were survival, survival with at least half the stock, and, for each contact, survival together with $2k\ge t$, $|2k-t|\le\sqrt t$ or $8|2k-t|\le t$. Diagnostics included exact equality, the joint threshold and half-stock condition, and all other calendar survival measurements.

We advanced the joint deficit and count distribution with integer weights of denominator 16, rounding each cell down on a $2^{-115}$ lattice. A credit received at zero deficit contributes to that cell even when it spills. We compared the sum of the retained masses with an upper bound from a separate backward survival recurrence at resolution $2^{-144}$. The maximum accumulated rounding error is $t2^{-144}$ because the row sums are at most one. Missing mass in any one event is at most the difference between the total upper and lower masses. This difference was below $10^{-18}$. A second implementation obtained stocks from the running minimum of the unrestricted walk. Both implementations gave identical count and stock histograms for the sampled paths. The 89,391,104 starts produced 139,361,275,559 completed steps. The initial stock of 2,771,910,656 units plus 69,725,239,865 units received balances the 69,636,035,694 units consumed, 2,850,161,599 spilled and 10,953,228 remaining.

\subsection{Uncertainty at the observation times}\label{num:bands}

For $X$ hits among $N$ independent starts at probability $p$, put $h=|X-Np|$ and $V=Np(1-p)$. Use the closed region
\[
  3h^2\le2c(3V+h).
\]
Here $c=13$ for one store and $c=12$ for the direct two-store study in Section~\ref{num:triangles}. For $|\lambda|<3$ the centred Bernoulli exponential moment is at most $\exp\{p(1-p)\lambda^2/[2(1-|\lambda|/3)]\}$. Every absolute moment of order at least two is at most the variance and $k!\ge2\cdot3^{k-2}$ for $k\ge2$. Multiplying over starts and choosing $|\lambda|=h/(V+h/3)$ gives a two-sided tail bound $2e^{-c}$ beyond the region. Known deterministic events admit only their deterministic counts. We invert the quadratic with outward rounding to obtain simultaneous probability intervals and propagate the full rectangle of possible values when calculating costs and ratios. With zero hits, the upper probability bound is positive and the upper cost bound is infinite. No independence across readouts is required.

For each primary comparison with a one-fifth perturbation, clipped to one when necessary, a count region at $c'=4$ under the alternative is disjoint from the null region. This gives individual power at least $1-2e^{-4}>.9633$. The one-store assignments start at $2^{21}$ per capacity and increase in blocks of $2^{18}$ until the power conditions hold. The direct two-store study selects multiples of $2^{20}$. The 1,296 one-store and 484 two-store probability checks have separate error bounds below .005859 and .005948.

The same cut-offs yield a sharper joint bound. Let $k$ be the first excluded upper count for an interior $p$, $h=k-Np$, $q=k/N$ and $v=Nq(1-q)$. If no such count exists, the upper tail is empty. Otherwise $h>8$. Exponential tilting as above and maximality of the mass at $k$ at parameter $q$ give $\PP_p(X=k)\le e^{-c}\PP_q(X=k)$. When $k<N$, successive upper-tail ratios decrease from $(N-k)p/((k+1)(1-p))$, so the geometric sum gives
\[
 \PP_p(X\ge k)\le e^{-c}\PP_q(X=k)(1+v/h).
\]
We have $v\le V+h<h^2/(2c)+2h/3\le h^2/8$. For $v\le3$ each adjacent mass under $q$ is at least half the central mass and the multiplier of $e^{-c}$ is at most $(1+3/8)/2$. For $v>3$ extract the central coefficient by integration over $[-\pi,\pi]$. The absolute value of the integrand is at most $\exp[-v(1-\cos t)]\le\exp(-2vt^2/\pi^2)$, giving $\PP_q(X=k)\le\sqrt{\pi/(8v)}$. The multiplier is then at most $\sqrt{\pi/8}(1/\sqrt3+1/\sqrt8)<3/4$. For $k=N$ the exclusion condition gives $h>2c(p+1/3)$, hence $h>c+4$ for $p\ge1/3$ and also for smaller $p$ since then $h>2N/3$. Thus $p^N\le e^{-h}<3e^{-c}/4$. Applying the same argument to the complementary count gives the lower-tail bound. Together the two families have error below
\[
  \tfrac34(2592 e^{-13}+968e^{-12})<.008855 .
\]

\subsection{Observed slopes and correlation}

\begin{figure}[htbp]
\centering
\includegraphics[width=\linewidth]{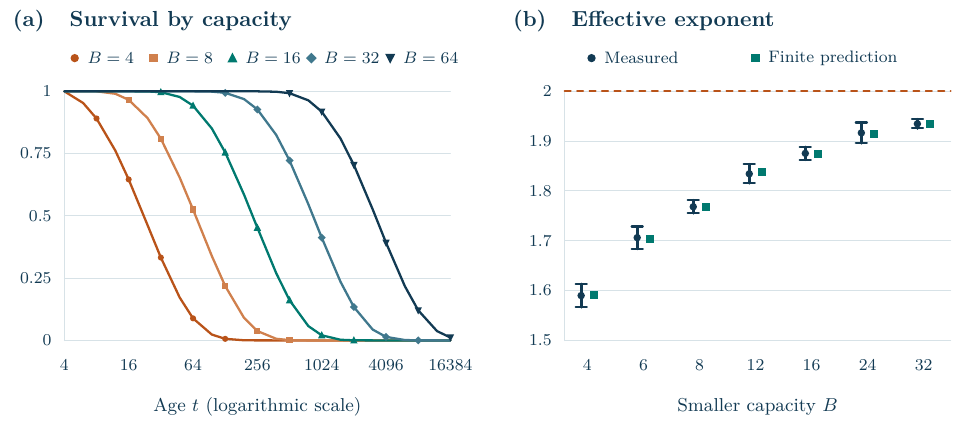}
\caption{Stock loss on a common observation calendar. In panel (a), the curves show empirical survival from full stores at the prescribed ages for five of the nine capacities. In panel (b), each point uses the ratio of unscaled slopes at a doubling. Bars show simultaneous uncertainty. The dashed line marks exponent two.}\label{num:calendar}
\end{figure}

Table~\ref{num:slopes} and Figure~\ref{num:calendar} compare the measured unmarked slopes with finite predictions. Every slope interval contains the corresponding long-time value at fixed capacity $-B^2\log\cos(\pi/(2B+3))$ after scaling. All nine intervals exclude the large-capacity limit $\pi^2/8$. All seven exponent intervals exclude each of the prespecified constant exponents $1,1.5,2,2.5,3$ at their respective doublings. The first effective exponent is about 1.590 and the last about 1.935. The last exponent lies closer to two and the final scaled loss lies closer to $\pi^2/8$. Both trends were predicted. Measurements through capacity 64 cannot distinguish functions that agree at all the observed capacities.

\begin{table}[htbp]
\caption{Survival on a common observation calendar. The finite and sampled columns give $S_B$. The final column compares the slopes at capacities $B$ and $2B$, each at its designated ages. Intervals use the simultaneous region in Section~\ref{num:bands}.}\label{num:slopes}
\centering
\begin{tabular}{@{}rrrrrrr@{}}
\toprule
$B$ & Ages & Starts & Finite & Sample & $S_B$ interval & $\gamma_B$ interval\\
\midrule
4 & 32--64 & 2,097,152 & .66169 & .66160 & $[.65344\mathord{,}.66976]$ & $[1.56664\mathord{,}1.61304]$\\
6 & 64--128 & 2,359,296 & .79544 & .79623 & $[.78682\mathord{,}.80565]$ & $[1.68368\mathord{,}1.72859]$\\
8 & 96--256 & 15,990,784 & .87890 & .87909 & $[.87579\mathord{,}.88240]$ & $[1.75524\mathord{,}1.78137]$\\
12 & 192--512 & 15,728,640 & .97699 & .97606 & $[.97239\mathord{,}.97972]$ & $[1.81530\mathord{,}1.85365]$\\
16 & 256--768 & 5,767,168 & 1.03263 & 1.03225 & $[1.02677\mathord{,}1.03773]$ & $[1.86261\mathord{,}1.88825]$\\
24 & 768--1536 & 3,670,016 & 1.09352 & 1.09476 & $[1.08431\mathord{,}1.10521]$ & $[1.89562\mathord{,}1.93749]$\\
32 & 1024--3072 & 13,893,632 & 1.12609 & 1.12534 & $[1.12130\mathord{,}1.12937]$ & $[1.92551\mathord{,}1.94405]$\\
48 & 2048--6144 & 6,553,600 & 1.16021 & 1.15991 & $[1.15414\mathord{,}1.16568]$ & --\\
64 & 4096--12288 & 23,330,816 & 1.17794 & 1.17737 & $[1.17402\mathord{,}1.18072]$ & --\\
\bottomrule
\end{tabular}
\end{table}

At $B=64$, the measurements resolved all three successive increases in cost with correlation for both the threshold and square-root window events in Table~\ref{num:marked}. At $\rho=1$ neither finite interval contains the ordered-limit coefficient $\pi^2/2$. A fixed fractional tolerance, a square-root window on a finite calendar and the ordered limits in time and tolerance define distinct comparisons.

\begin{table}[htbp]
\caption{Marked costs $S_{64}$ at ages 4,096 and 12,288. The threshold is $2k\ge t$ and the window is $|2k-t|\le\sqrt t$. Each finite forecast is followed by the measured value and simultaneous interval.}\label{num:marked}
\centering
\begin{tabular}{@{}lrrcrrc@{}}
\toprule
&\multicolumn{3}{c}{Threshold}&\multicolumn{3}{c}{Window}\\
\cmidrule(lr){2-4}\cmidrule(lr){5-7}
$\rho$ & Finite & Sample & Interval & Finite & Sample & Interval\\
\midrule
$0$ & 1.18055 & 1.17983 & $[1.17494\mathord{,}1.18472]$ & 1.18293 & 1.18295 & $[1.17880\mathord{,}1.18710]$\\
$1/2$ & 1.45117 & 1.44818 & $[1.44074\mathord{,}1.45561]$ & 1.27259 & 1.27190 & $[1.26741\mathord{,}1.27639]$\\
$3/4$ & 1.78421 & 1.77856 & $[1.76704\mathord{,}1.79008]$ & 1.42060 & 1.41805 & $[1.41294\mathord{,}1.42316]$\\
$1$ & 3.27411 & 3.26285 & $[3.20058\mathord{,}3.32526]$ & 1.77690 & 1.77652 & $[1.76945\mathord{,}1.78359]$\\
\bottomrule
\end{tabular}
\end{table}

All 714 primary and 582 diagnostic counts lay within the prespecified bands. The 43 zero-hit observations were survival diagnostics. All primary comparisons excluded both one-fifth perturbations. Among the diagnostic intervals, 515 excluded the decrease and 464 excluded the increase. The intervals excluded independence of mark and sign in 683 of 765 correlated comparisons, including every threshold and every joint threshold and half-stock comparison, but only 87 of 153 fixed windows. The remaining 82 comparisons do not resolve independence.

At probability one, a test based on the support of the distribution and a closed probability interval differ in power. With $f$ observed failures, the quadratic at one becomes $3f^2\le26f$. The interval excludes one only when there are at least nine failures, while a single failure contradicts a deterministic forecast. At $(B,t)=(24,32),(32,48),(48,96)$ there were 11, 20 and 3 failures. Under the respective finite predictions, the probabilities that the interval excludes one are approximately .95218, .92842 and .00781, compared with .99999951, .99999888 and .96550 for the support test. These probabilities follow from
\[
 \PP(f\ge j)=1-\sum_{i=0}^{j-1}\binom Ni(1-p)^i p^{N-i},
 \qquad j=9\ \text{or}\ 1.
\]
Only the last decision changes. The support rule would give 465 upward exclusions among the diagnostics.

\subsection{Conditional calculations and finite-window bounds}\label{num:strokeBounds}

An independent calculation of the joint forecast tracks the stock $s$ and cumulative spills $j$ at time $t$. Conservation fixes the number of debits at $d=(B+t-s-j)/2$. Conditional on the entire sign path, contact digits remain independent. Hence the generating polynomial of the replacement count, multiplied by $8^t$, is
\[
 (a+bz)^{t-d}(b+az)^d,\qquad a=4+r,\quad b=4-r .
\]
When a debit replaces a credit, the difference between the new and old polynomials is the product of $(a-b)(z-1)$ and the polynomial for the remaining steps. Summing from degree $k$ upwards telescopes, so the change in the unnormalised tail is $(a-b)c_d$, with $c_i$ the coefficient of degree $h=k-1$ in $P_i=(a+bz)^{n-i}(b+az)^i$, $n=t-1$. For $0<r<4$, multiplying $zP_i'$ by $a^2-b^2$ and using $(a^2-b^2)z=a(b+az)-b(a+bz)$ gives
\[
 (n-i)ab\,c_{i+1}
  =[h(a^2-b^2)+(n-i)b^2-ia^2]c_i+iab\,c_{i-1}.
\]
Start with the binomial tail and coefficient at $i=0$, omitting the term multiplied by zero. At $r=0$ the tail is independent of $d$, and at $r=4$ the count equals $d$.

The second stock recursion rounds down in units of $2^{-123}$, discarding spill counts above 1,536. An integer walk count without the spill coordinate gives the exact total live mass. The difference bounds the loss in any joint event and was at most $5\,10^{-30}$ at the selected ages. The two calculations agreed on all 225 survival probabilities and on all 1,428 enclosures for stocks, totals and mark tests at the 51 readouts.

To compare with the ordered limit, use a positive window for $X=2k-n$. Let $p=\PP(\mathrm{live},|X|\le n\varepsilon)$ and $Z(s)=\E[e^{sX}\mathbf 1_{\mathrm{live}}]$. At price $s$, the factors for increasing and decreasing deficit are
\[
 \frac{(4+r)y+(4-r)/y}{16},\qquad
 \frac{(4-r)y+(4+r)/y}{16},\qquad y=e^s.
\]
At the upper deficit boundary, a step increasing the deficit terminates the path. At zero, a step decreasing the deficit leaves it unchanged. Write $M_s$ for the resulting matrix. If $1\le v_i\le e^D$ and $e^\ell v\le M_s v\le e^h v$, iteration gives
$e^{n\ell-D}\le Z(s)\le e^{nh+D}$.
At $s\pm c$, $c\ge0$, allow separate vectors, a common enlarged $D$ and common upper exponent $u$. Comparing terms inside the window and in each tail gives
\[
 p\le e^{|s|n\varepsilon} Z(s),\qquad
 Z(s)\le e^{|s|n\varepsilon}p+
  e^{-cn\varepsilon}\{Z(s+c)+Z(s-c)\}.
\]
For $n(\ell+c\varepsilon-u)\ge\log4+2D$ the tails contribute at most half the lower bound on $Z(s)$, so
\[
 -h-|s|\varepsilon-D/n\le-\log(p)/n
 \le-\ell+|s|\varepsilon+(D+\log 2)/n.
\]
The lower cost bound still applies without the separation test. All tested times are even, so alternating debits and credits with matching replacement signs give positive mass.

The proposed prices corresponded to rational $y$, with $y=1$ at $r=0$, $y=2^{80}$ at $r=4$ and $e^c=1+\varepsilon/8$. The row inequalities can be checked by clearing denominators. We used entries proportional to $w_i(g/2^{240})^i$ with positive integers $w_i$, $0<g\le2^{240}$, bracketing the row ratios at resolution $2^{-180}$. The row inequalities held at 151,056 sites across 504 vectors. For the nine sampled capacities and the additional capacities $128,256,512,1024,2048$, we took $\varepsilon=10^{-4j}$ for $j=1,\ldots,4$ and $n=10^{12+8i}$ for $i=0,\ldots,4$, at all four correlations. Of the 1,120 comparisons, 720 gave two-sided bounds and 400 only a lower cost bound. Table~\ref{num:strokewindows} shows the latest time and smallest tolerance. Even this window permits $5\,10^{27}$ replacement counts on each side.

\begin{table}[htbp]
\caption{Deterministic bounds for $-B^2\log(p)/n$ at $n=10^{44}$ and $\varepsilon=10^{-16}$. The final column gives the ordered limit rounded to eight decimal places. All values follow from the physical transition law.}\label{num:strokewindows}
\centering\small\setlength{\tabcolsep}{4pt}
\begin{tabular}{@{}lccr@{}}
\toprule
$\rho$ & $B=64$ & $B=2048$ & Limit\\
\midrule
$0$ & $[1.1779551065\mathord{,}1.1779551066]$ & $[1.2318954756\mathord{,}1.2318954757]$ & 1.23370055\\
$1/2$ & $[1.3188715208\mathord{,}1.3188715209]$ & $[1.3792401532\mathord{,}1.3792401533]$ & 1.38126110\\
$3/4$ & $[1.5987087857\mathord{,}1.5987087858]$ & $[1.6718706835\mathord{,}1.6718706836]$ & 1.67432040\\
$1$ & $[4.6420081132\mathord{,}4.6420081134]$ & $[4.9251799197\mathord{,}4.9251799663]$ & 4.93480220\\
\bottomrule
\end{tabular}
\end{table}

\section{When is a fivefold cost visible?}\label{num:triangles}

Both stores start full, each with capacity $b$. Each offer deposits or withdraws a packet at one store. Each of the four offers has probability $1/4$. Service ends if a withdrawal cannot be funded or if the total stock falls below $b$ after a transaction. Testing readiness does not withdraw a second packet. In design A, either withdrawal switches the bearer. In design B, a withdrawal from the first store or a deposit at the second switches it, even when that deposit spills. Both alternatives are supplied at the station. With three external work packets per completed slot, the implementation pays one unit for service and one for any switch. A withdrawal contributes one unit and a deposit draws one unit. Thus for $t$ completed slots, $k$ changes, $h$ spills and terminal stocks $x,y$,
\[
  2b+3t=x+y+t+k+\text{unused supply}+h .
\]
This balance applies to completed operations at the specified gate. It assumes the alternatives and supply ports exist.

We compare $C_A/C_B$, where $C_i=-t^{-1}\log P_i$ and $P_i$ is the probability of remaining ready and live at every step with $|S_i|\le m$ at the end. Here $S_i=2k_i-t$, $m=\lfloor 2t\varepsilon\rfloor$. With spill counts $h_1,h_2$,
\[
 S_A=2b-x-y-h_1-h_2,\qquad S_B=y-x-h_1+h_2 .
\]
Both identities include any unfinished terminal excursion. The prediction of Theorem~\ref{tri} takes three limits in sequence. Time tends to infinity at fixed positive tolerance, then tolerance tends to zero, and finally capacity tends to infinity. At finite times, even the order of the costs can change.

\subsection{Fair offers without reweighting}

We coupled the two contacts to the same physical transactions, retained all spills and stopped at death or the last scheduled age. A deterministic calculation selected overlapping finite horizons from a shared grid of powers of two and intervening midpoints to avoid events too rare to resolve at the chosen sample sizes. We kept exact equality as a separate diagnostic and merged coincident integer radii. Independent count recursions propagate all four offers from the full state in deficit and mark coordinates. At each step, each allowed successor receives the previous integer multiplicity once per offer and its mark count increases by one if the offer causes a switch, and by zero otherwise. The denominator at $t$ is $4^t$. These forecasts are independent of the sampled paths.

\begin{figure}[!htbp]
\centering
\includegraphics[width=\linewidth]{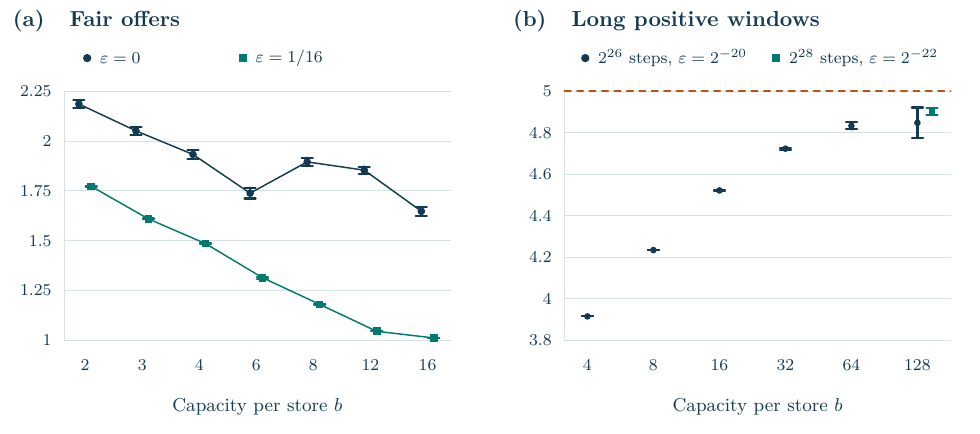}
\caption{Ratio of finite negative log costs. Panel (a) shows fair sampling at the longest age per capacity, with exact equality and a positive tolerance. Panel (b) shows the long positive-window bounds. The marker on each bar in (b) indicates the interval midpoint. The extra circle compares capacity 128 at the same age and tolerance as 64. The dashed line marks the ordered limit in (b).}\label{num:different}
\end{figure}

The 5,316,280,320 assigned histories comprised 246,640,179,892 attempts. Each of the 484 probability comparisons met its planned count bound. Table~\ref{num:direct} gives the latest readout at each capacity at $\varepsilon=1/16$, and Figure~\ref{num:different} shows the effect of the window. All 162 simultaneous log-cost ratio intervals lie within $[.805395,2.206309]$. Every interval excludes five, and 156 exclude equality of costs. At capacity 16 and $\varepsilon=1/64$, the ratio intervals at 64, 256 and 512 steps are enclosed by $[.93981,.94239]$, $[1.31889,1.32277]$ and $[1.60613,1.61538]$. At the last age, widening the tolerance to $1/16$ reduces the ratio to about 1.012. All 147 comparisons of doubled capacities at fixed time and for the same event excluded exact factors of four and eight. The only interval containing two, $[1.99635,2.00279]$, compared capacities 6 and 12 under B at age 64 and count radius one.

\begin{table}[htbp]
\caption{Direct counts, including spill histories. The finite ratio is the ratio of the two log costs calculated from integer word counts. Intervals use the simultaneous bounds for the original probabilities, with all assigned histories in the denominator.}\label{num:direct}
\centering
\begin{tabular}{@{}rrrrrrr@{}}
\toprule
$b$ & Age & Starts & Hits A & Hits B & Finite ratio & Ratio interval\\
\midrule
2 & 32 & 2,143,289,344 & 301,038 & 14,392,070 & 1.773072 & $[1.770667\mathord{,}1.775155]$\\
3 & 48 & 761,266,176 & 447,631 & 7,491,770 & 1.609456 & $[1.607507\mathord{,}1.611921]$\\
4 & 64 & 216,006,656 & 445,497 & 3,365,249 & 1.485906 & $[1.483154\mathord{,}1.488575]$\\
6 & 96 & 25,165,824 & 303,938 & 874,323 & 1.315269 & $[1.309850\mathord{,}1.319148]$\\
8 & 192 & 765,460,480 & 4,724,418 & 10,299,868 & 1.180909 & $[1.179964\mathord{,}1.181840]$\\
12 & 384 & 1,323,302,912 & 13,705,998 & 16,731,473 & 1.045650 & $[1.045050\mathord{,}1.046223]$\\
16 & 512 & 81,788,928 & 2,548,067 & 2,657,913 & 1.012361 & $[1.010563\mathord{,}1.014075]$\\
\bottomrule
\end{tabular}
\end{table}

All 324 marked observations ruled out a denominator restricted to survivors and both one-fifth perturbations. Six upward perturbations were capped at one. The data ruled out independent fair marks in 304 of 324 comparisons. Excluding histories with spills conflicted with all 80 marked comparisons requiring exactly half the steps to be switches. At capacity two and time 32, A had 1,664 live exact-half paths of which six had no spill. B had 3,439,556 such paths of which eleven had no spill. Eleven spill-free controls had zero hits, comprising one for survival alone, six for A and four for B. Their simultaneous upper probability bounds were positive and at most $1.272\,10^{-6}$. Excluding spills on the basis of their asymptotic cost would change the finite experiment.

\subsection{Bounds for positive tolerances under the target law}\label{num:finiteBounds}

An independent calculation allows much longer positive windows. Index the deficit triangle by $i,j\ge0$, $i+j\le b$, with full start $o=(0,0)$. Write $P$ for one quarter of its nearest-neighbour adjacency matrix. The full live kernel $Q$ adds one loop of weight $1/4$ per zero coordinate. For either symmetric kernel $R$, take a positive integer vector $v$ and verify
\[
  \ell v\le Rv\le uv,\qquad 1/2\le\ell\le u<1,\qquad
  \alpha=\frac{v(o)}{\min v},\qquad \beta=\frac{v(o)^2}{\sum_x v(x)^2}.
\]
The total live mass at time $n$ is at most $\alpha u^n$ by induction. At even $n$ the return mass is the squared norm of row $o$ of $R^{n/2}$. Its inner product with $v$ is at least $\ell^{n/2}v(o)$, giving return mass at least $\beta\ell^n$. We verified the row inequalities with integers at every state, including both boundaries. The test vectors approximate the separated solutions, but only the row inequalities enter these estimates.

Take $t$ divisible by four and $M=b+m<t$. In design A, a successful path has at most $M$ spills. Removing $s$ spills leaves the subsequent stocks unchanged, giving a spill-free path of length $t-s$ with at most $\binom ts 2^s$ possible reinsertions. Since $2u_P\ge1$, the sum of the resulting upper bounds is at most $\alpha_P u_P^t\sum_{s\le M}\binom ts$. Weighting by $(M/t)^s\ge(M/t)^M$ bounds the sum by $\exp\{M[1+\log(t/M)]\}$. Conversely, every spill-free return has exact balance. For design B put $n=t/2$ and let $a_k$ be the mass returning to $o$ with $k$ switches in $n$ steps. Swapping the store labels gives $a_k=a_{n-k}$ even when spills occur. Two concatenated returns therefore give an exact-half event of mass $\sum_k a_k^2\ge(\sum_k a_k)^2/(n+1)$. Concatenation requires no refill. We obtain
\[
\begin{aligned}
 \beta_P\ell_P^t &\le P_A\le\alpha_P u_P^t\exp\{M[1+\log(t/M)]\},\\
 \beta_Q^2\ell_Q^t/(n+1)&\le P_B\le\alpha_Q u_Q^t.
\end{aligned}
\]
Even at $t=10^{24}$ and $\varepsilon=10^{-16}$, the count radius $m/2$ about $t/2$ is $10^8$. For $b=2$ the outward bounds give the interval $[3.67278653697155,3.67278653697161]$ for the ratio. The corresponding intervals are $[4.52439174211904,4.52439174212002]$ at 16 and $[4.99512902097420,4.99512903362857]$ at 2,048. These bounds are deterministic and use no sampled successes.

\subsection{Long positive windows with all offers retained}\label{num:importance}

The short experiment resolves the effect of excluding spills. At longer horizons, fair sampling rapidly becomes inadequate for estimating the probabilities of rare histories. The long-horizon experiment uses importance sampling with the same four physical offers, payment rules, switch conditions and target probability. For capacities $4,8,\ldots,128$ in successive doublings, the observation ages were $2^{22},2^{24},2^{26}$, with an additional age $2^{28}$ at 128. We used $\varepsilon=2^{-j}$ for $j=16,18,20,22$ whenever $m\ge128$. Each of the 19 combinations of capacity and age had 16 separately assigned paths per arm. The 40 paired windows reuse paths at the same age. The primary comparison uses the latest age and narrowest eligible window at each capacity. The calendar was chosen for resolution under the proposed sampling law and supplies no independent estimate of the scaling exponent.

\paragraph{A likelihood for every allowed history.}
Write $p$ for a fixed proposal row and $p'$ for the actual row, which can depend on the observed past. Each row partitions $D=2^{60}$ integer outcomes into four positive counts. A fatal offer has count one. For each completed path $\omega$, write $W(\omega)$ for the product of its actual conditional probabilities. If $E$ denotes the required event, then
\[
 P_i=\E_W\left[\frac{\Ind{E}}{4^t W(\omega)}\right].
\]
Indeed, every successful word occurs with positive probability and its proposal factors cancel separately. We set the contribution to zero at death since no continuation can qualify. This proof includes the last incomplete excursion and does not assume symmetry of the proposal.

Positive integer vectors $v$ and bounds $\ell,u$ are chosen separately for each arm and capacity. These are different from the vectors for the physical kernels. For every live transition $x\to y$ with spill indicator $I$, verify that
\[
 \ell\le\frac{v(y)}{4p(x,a)v(x)q^I}\le u,\qquad
 q=2^Q\ \text{in A},\qquad q=1\ \text{in B},
\]
where $a$ is the offer and $Q>0$ in A. Multiplication bounds the inverse weight under the static row between $\ell^t$ and $u^t$ times $q^h v(o)/v(x_t)$. In A, a hit requires $h\le b+m$. Summing against the static proposal thus gives a deterministic upper bound on the probability
\[
  P_i\le \min\{1,u^t M q^{b+m}\},\qquad M=v(o)/\min v .
\]
This bound applies even if the sample contains no hits.

\paragraph{Sampling the second contact.}
In A, take $p'=p$. In B, the signed sum can deviate substantially from its target even when survival is likely. Use a function $g$ on the stocks, with $g(o)=0$, $|g|\le65$, on the lattice of width $1/K_0$, $K_0=2^{34}$. At step $i$ let
\[
 Z_i=S_{B,i}+g(x_i),\quad L_i=t-i+512,\quad
 \Delta_i=\pm1+g(x_{i+1})-g(x_i)
\]
on live offers. Put $\Delta_i=0$ on fatal offers for the row calculations. Before each offer, switch permanently to the base row if $|Z_i|>L_i/6$. Until this happens, put $k_i=\operatorname{trunc}(5K_0 Z_i/L_i)$, rounding towards zero. At each cumulative count boundary with assigned integer slope $d_j$ subtract $\operatorname{trunc}(k_i d_j/K_0)$. The two outer slopes vanish and adjacent slopes agree across fatal offers. For a live count $c$ with adjacent slope difference $d$, the checked inequality
\[
 \tfrac56|d/c-\Delta_i|+|\Delta_i|/K_0+2/c<2^{-30}
\]
bounds the error from the approximation and both truncations. Thus $p'/p=1-5Z_i\Delta_i/L_i+\xi_i$ with $|\xi_i|\le2^{-30}$. The check $|\Delta_i|\le1.001$ ensures positive probabilities even at the boundary. Since the outer boundaries do not change, the probabilities sum to one. Switching to the base row changes only the proposal. All observations are retained.

Set $R_0=\sum_i k_i^2$ with $k_i=0$ after fallback. Since $-\log(p'/p)\ge 5Z_i\Delta_i/L_i-2^{-30}$ before fallback, the log correction $\sum\log(p/p')$ is bounded below by $-J$ with
\[
 J=\frac52\left(\frac{R_0/K_0^2+2t/K_0}{25}
         +1.003\log\frac{t+512}{512}\right)+t2^{-30}.
\]
Indeed $2Z_i\Delta_i=Z_{i+1}^2-Z_i^2-\Delta_i^2$. The initial square vanishes, the terminal square is nonnegative, and interior losses have coefficients $1/[L_i(L_i+1)]\le1/L_i^2$. Truncation costs at most $2/K_0$ in each square of $5Z_i/L_i$. Summing $1/L_i$ gives the logarithmic bound. Stopping this calculation at fallback is valid since the remaining log correction is zero.

\paragraph{Bounds from the observed paths.}
For a hit, set $Y=v(o)q^h/v(x_t)$ in A and $Y=v(o)e^{-J}/v(x_t)$ in B. Set $Y=0$ otherwise. Then $\E_W[\ell^tY]\le P_i$. Round each positive $Y$ downward to a power of two using a lower bound for its log. Sum downward in units of $2^{e_{\max}-160}$, where $e_{\max}$ is the largest exponent present. This rounding can only decrease each path's contribution to the mean. For the resulting $\overline Y$,
\[
   P_i\ge 2^{-16}\ell^t\overline Y
\]
except with probability at most $2^{-16}$ by Markov's inequality. The factor $2^{-16}$ is a confidence allowance. The statistic with that factor is a lower bound and has downward bias. It is zero without a hit. Combining it with the upper probability bound gives a cost interval $[D_i,H_i]$ and a ratio interval $[D_A/H_B,H_A/D_B]$ when all endpoints are positive and finite. For all 80 probability bounds the simultaneous error is at most $80/65536$. Five groups contained contributions smaller than the final summation increment. For one exact power of two, $2^{80}$, directed rounding of the logarithm gave an exponent of 79. In each case the rounding error reduces the computed value.

\paragraph{Resolution expected before sampling.}
We required the proposal rows to give a high probability of obtaining enough qualifying hits. In A, survival with $h\le m$ suffices for a hit since $m\ge b$. A second positive vector $w$ satisfies the component bound
\[
 \frac14\sum_{\rm live}(2/q)^I w(y)\le z w(x).
\]
Using the lower likelihood inequality and iterating this bound gives
\[
 \PP_p\{\text{live},\,h\ge s+1\}
 \le (z/\ell)^t\,\frac{w(o)}{v(o)}\max_x\frac{v(x)}{w(x)}\,2^{-(s+1)} .
\]
The chance of an early death in either arm is at most $2t/D$.

In B, the absolute value of the mean live increment under the static proposal is at most $2^{-31}$ and its second moment is at least .249. Before fallback its perturbed mean is $-5Z_i\E_p[\Delta_i^2]/L_i$ up to absolute error $2^{-29}$. Expand the square and absorb $2|Z_i|2^{-29}$ by $.49Z_i^2/L_i+L_i2^{-58}/.49$. Using $\Delta_i^2\le1.003$ yields
\[
 \E_{p'}[\Ind{\rm live} Z_{i+1}^2\mid x_i,Z_i]
 \le(1-2/L_i)Z_i^2+1.01 .
\]
By induction the expected square on paths still guided, including first crossings, is at most $1.01 L_i$. Freeze $Z_i^2/L_i^2$ on the first crossing and set it to zero on earlier death. Its expected increase is at most $1.01/(L_i-1)^2$ since $L_i(L_i-2)\le(L_i-1)^2$. Crossing contributes more than $1/36$. The probability of a crossing is therefore at most $36(1.01)/511$. The probability of missing the terminal window without crossing is at most $1.01\cdot512/(m-65)^2$. The expected value of $R_0/K_0^2$ before fallback is bounded by $25(1.01)\log((t+512)/512)$. Combining Markov's inequality at 1,600 with these bounds gives the following upper bound on the probability of failing to qualify.
\[
 \frac{2t}{D}+1.01\left(\frac{36}{511}+\frac{512}{(m-65)^2}
     +\frac{25}{1600}\log\frac{t+512}{512}\right)<.423 .
\]
The bound for design A is below $10^{-4}$. With a hit, no fallback and $R_0/K_0^2\le1600$, we have $J+\log2<196$ in B. It therefore suffices for the planned primary resolution to have one such hit per arm and setting. The probability that any setting lacks a qualifying hit in either arm is bounded by $19(.423^{16}+10^{-64})<.000020$. The same paths cover all wider tolerances at that age.

\paragraph{A control with an exactly calculable probability.}
At $b=2,t=8$ we used full inverse weights and checked all $4^8$ words per arm. Two radii, 0 and 2, were measured on 262,144 assignments per arm. For the weighted indicator $X$, enumeration gives its exact second moment by summing $4^{-8}X$ over successful words. If $M_0$ bounds $X$ and $V_0$ its variance, then $\E|X-\E X|^j\le V_0 M_0^{j-2}$ for $j\ge2$. The exponential argument of Section~\ref{num:bands} gives a two-tail bound $2\exp[-Nh^2/(2(V_0+M_0 h/3))]$ at deviation $h$ of the sample mean. We required $Nh^2\ge24(V_0+M_0h/3)$ and allowed an additional $2^{-70}$ for downward rounding. All four intervals include the exact original probabilities and exclude both the unweighted proposal probabilities and conditioning on survival alone. For example, A at equality gave 123,567 hits, an unweighted fraction above .47. The weighted interval $[.089573719912,.092334976183]$ contains $745/8192$. The combined error probability of the four controls is at most $8e^{-12}$. Combining this with the 80 probability bounds and the possible absence of a qualifying hit gives total error below .001291.

\subsection{Contribution of the observations to the likelihood bounds}

Across the long paths, 25,501,368,320 offers were completed without a fatal step or a switch to the base proposal. All 608 histories passed every applicable window. Since every history qualified, the raw hit fractions cannot distinguish the two designs. The recorded terminal states, spills and feedback costs do affect the likelihood bounds. Table~\ref{num:prospect} compares the observed bounds with those obtained before sampling. At least half the proposal mass qualifies in each arm. Thus $\ell^t v(o)/(2\max v)$ times $1$ in A or $e^{-196}$ in B gives a deterministic lower mass. Together with the upper probability bounds from the static proposal, these bounds already order all six primary ratios. The observations raise the lower probability bounds for both arms at every primary readout. At the earliest age and widest window for capacity 128, the measurement for design A gave a weaker bound than the calculation before sampling, by about 3.197 natural logarithmic units. Table~\ref{num:allwindows} gives all forty comparisons, retaining the registered bounds throughout.

\begin{table}[H]
\caption{Long windows. The first interval uses only proposal inequalities. The second uses the observed, downward-rounded inverse likelihood bounds. At $b=128$ the primary readout has a longer horizon and smaller tolerance than at $b=64$.}\label{num:prospect}
\centering
\begin{tabular}{@{}rrrrr@{}}
\toprule
$b$ & $t$ & $\varepsilon$ & Before sampling & With observations\\
\midrule
4 & $2^{26}$ & $2^{-20}$ & $[3.915240\mathord{,}3.915802]$ & $[3.915368\mathord{,}3.915757]$\\
8 & $2^{26}$ & $2^{-20}$ & $[4.234233\mathord{,}4.235766]$ & $[4.234621\mathord{,}4.235646]$\\
16 & $2^{26}$ & $2^{-20}$ & $[4.519859\mathord{,}4.524378]$ & $[4.521212\mathord{,}4.523702]$\\
32 & $2^{26}$ & $2^{-20}$ & $[4.713813\mathord{,}4.729815]$ & $[4.718838\mathord{,}4.728400]$\\
64 & $2^{26}$ & $2^{-20}$ & $[4.798003\mathord{,}4.855505]$ & $[4.817228\mathord{,}4.850281]$\\
128 & $2^{28}$ & $2^{-22}$ & $[4.867319\mathord{,}4.924826]$ & $[4.885738\mathord{,}4.918080]$\\
\bottomrule
\end{tabular}
\end{table}

At $b=128$, the earliest and widest interval contains five. The latest one at the same tolerance $2^{-16}$ spans $[3.88864,4.91808]$. Tightening the tolerance to $2^{-22}$ raises the lower endpoint to about 4.886. At fixed capacity and age, the same 16 paths passed the tightest eligible window. Consequently, the analytical spill cap accounts for \emph{all} variation in this lower endpoint with tolerance. The measurements at $2^{26}$ and $2^{-20}$ leave the 64 and 128 intervals overlapping. The last comparison in Table~\ref{num:prospect} separates them by changing both the age and the tolerance.

\paragraph{Power of the interval comparison.}
A test based on disjointness of the individual cost intervals and the bounds in Section~\ref{num:finiteBounds} can have very little power even when the bounds are narrow. If every contributing path in A has at most $s$ spills, then $\overline Y\le M2^{Qs}$. In B the same inequality holds with $Q=0$. Hence a \emph{reported upper endpoint} necessarily satisfies
\[
 H_i\ge L_i(s)=-\log\ell-\frac{\log M+(Qs-16)\log2}{t}.
\]
This argument bounds the reported endpoint alone. If the deterministic lower endpoint lies below the forecast upper end and $L_i(s)$ exceeds the forecast lower end, overlap is forced. For the ratio, the reported lower endpoint is at most $D_A/L_B$, and its upper endpoint is at least $L_A(s)/D_B$. These comparisons can be made without observing any weight.

Given nonempty estimates, $s=b+m$ forces overlap in all 40 B and 32 A costs, including every primary pair, and in the same 32 ratios. Using the shared hits in the narrowest windows gives $s=b+128$, forcing 37 A and 37 ratio overlaps. The observed maximum spill count in A alone suffices to establish overlap for all 40 pairs. For the eight exceptions to the first calculation, the respective sufficient spill thresholds in Table~\ref{num:spillcheck} imply that any defined disjoint interval requires a surviving A path above its threshold. The preceding inequality for $w$ gives a log probability below $-74.95$ for each such path. Summing over eight windows and 16 assignments still gives a probability below $10^{-29}$. This is a property of the sampling scheme under the assumed model. A missing hit instead gives an unbounded interval.

A disjoint result is possible in principle in those eight windows. Start with $m+b$ left deposits at full stocks, then $(t-m)/2-b$ pairs of left withdrawal and deposit, then $b$ left withdrawals. This legal word has $S_A=-m$, ends at a minimum of the vector and realises the largest possible spill count. In each of the eight cases, fifteen copies of this word and one word alternating left withdrawal and deposit give a disjoint upper endpoint even after rounding. The alternating word gives a hit for all narrower windows. The intervals are therefore almost certain to overlap, which severely limits this comparison. The short experiments with fair offers and the exact controls for short words directly test the physical event and its sampling law. The approach to five in the long intervals depends essentially on the proved likelihood bounds.

Section~\ref{num:history} gives complementary finite tests of the events being counted. In particular, Table~\ref{num:smallcounts} separates a second change from readiness for another demand, and Tables~\ref{num:cuttable} and~\ref{num:paircuts} separate the source of repair, subsequent work uptake and endpoint occupancy.

\FloatBarrier
\Needspace{10\baselineskip}
\subsection{Can rejected deposits predict a shortfall in revisions?}\label{num:spillpairs}
The preceding comparisons count histories that meet a prescribed revision rate. We now drop the rate requirement and ask what the surviving histories tell us about the cost of imposing it. A full store rejects incoming packets. Over a long period, a system that loses many packets this way can afford fewer withdrawals. In A every withdrawal triggers a revision, so we expect a shortfall in revisions. In B the trigger at the second store is a deposit, even if the store rejects it. The two stores can then offset each other's contributions to the shortfall.

For each history that remained in service and ready throughout $t$ steps, we recorded the numbers $h_1$ and $h_2$ of packets rejected by the two stores and the number $k$ of revisions. With capacity $b$ per store and target rate $1/2$, we measured the projected shortfall $p$ and the observed shortfall $d$ on the same scale. They are given by
\[
  p=\frac{b}{t}(w_1h_1+w_2h_2),\qquad
  d=b\left(\frac12-\frac{k}{t}\right).
\]
The weights $w_1,w_2$ are the entries of $S^+C$ in Theorem~\ref{th:spill}. Here $S$ is the covariance matrix of the two net debits before storage limits apply. The column $C$ gives their covariances with the revision indicator. The offers are independent over time. The theorem predicts that the two means approach the same value as time increases at each capacity and then capacity grows. A nonzero limiting value signals an extra leading cost.

\noindent\textit{Paired measurements.}
We applied both rules to each history and added a third rule, C, which reverses A's decision independently with probability $1/4$ at every step. Before selecting survivors we estimated the weights from $2^{26}$ independent offers with the corresponding decisions. The population weights are $(1/2,1/2)$ for A, $(1/2,-1/2)$ for B and $(1/4,1/4)$ for C.

We sampled histories at $t/b^2=2,8,32,128$. At each horizon we drew 16,384 histories for each of $b=4$ and $8$, then 8,192 for $b=16$, 4,096 for $b=32$ and 2,048 for $b=64$. Long survival is rare. Working backwards from the last step, we computed the probability of continued service and readiness from each stock level. We then sampled forwards, weighting each offer by the chance of surviving the remaining steps from the stocks it would leave. This samples the conditional law without using the revision count.

At $t=2b^2$ we also started 250,000 ordinary histories per capacity. Of these 1,250,000 starts, 75,764 survived. At each capacity the count was within 1.45 standard deviations of its binomial mean. A separate forward calculation tracked the probability of reaching each stock pair and the corresponding probability-weighted sums for the two spill counts and three revision shortfalls. Across the two sampling methods all 125 sample means were within 2.53 standard errors of their finite predictions.

\begin{figure}[!htbp]
\centering
\includegraphics[width=\linewidth]{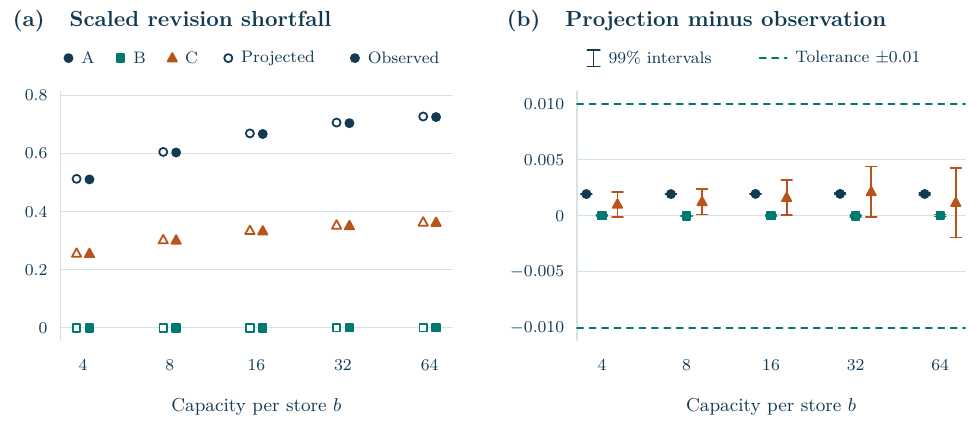}
\caption{Revision shortfalls among histories that remained ready and in service. In (a) open symbols show mean projections from rejected deposits and filled symbols show mean shortfalls from revision counts. In (b) the bars show simultaneous intervals for the paired differences. Some intervals are narrower than the symbols. The dashed lines mark the chosen tolerance.}\label{fig:paired}
\end{figure}

Figure~\ref{fig:paired} compares the measurements at $t=128b^2$. We chose a tolerance of $0.01$ in scaled units before sampling. For the five capacities and three rules, we formed approximate simultaneous 99\% intervals for the means of $p$, $d$ and $p-d$ with a Bonferroni adjustment over all 45 estimates. We used Student critical values and computed each difference within a history. For $p$ and $p-d$ we used the delta method to include the variance of the independent weight estimates. All 15 intervals for the difference lay within $[-0.0044,0.0044]$. At every capacity the intervals for both means lay above zero for A and C and within the tolerance of zero for B.

In A the difference comes from the stock deficit at the end of the observation period. With terminal stocks $x,y$ and the population weights, $p-d=b(2b-x-y)/(2t)$. At $b=64$ the mean difference fell from $0.12440$ to $0.03094$, $0.00773$ and $0.00195$ over the four horizons. The stock identities bound $|p-d|$ in both A and B by $b^2/(2t)$ with the population weights. At the longest horizon this bound alone is below the tolerance. Rule C introduces random variation, but its expected shortfall is still half that of A.

\Needspace{6\baselineskip}
\noindent\textit{When both stores change together.}
To test the projection when net resource use alone cannot determine the revision count, we also allowed a withdrawal from both stores or a deposit at both. Each of the six offers has probability $1/6$. A joint offer requests or supplies one packet per store. We keep the same storage and readiness tests. We study only the reserve balances and revision counts here, since the three work packets in the original implementation would not cover service, a revision and two deposits. Rule D counts a withdrawal from the first store alone, a joint withdrawal or a deposit at the second store alone. Rule E counts a withdrawal from either store alone or a joint deposit. For example, a joint withdrawal followed by a separate deposit at each store gives no revisions under E. A joint deposit followed by a withdrawal from each store gives three revisions. Both sequences have zero net use before storage limits.

For these correlated offers the diagonal entries of $S$ are $2/3$ and the off-diagonal entries are $1/3$. The six offers give weights $(2/3,-1/3)$ for D and $(0,0)$ for E. We drew 4,096 histories at $t=64b^2$ for each of $b=8,16,32,64$. We used a separate Bonferroni adjustment for approximate simultaneous 99\% intervals on the eight paired differences. Table~\ref{tab:paired} gives the results at the largest sampled capacity for all five rules.

\begin{table}[!htbp]
\caption{Paired measurements at capacity 64. Rules A--C share 2,048 histories of 524,288 steps. Rules D and E share a separate sample of 4,096 histories of 262,144 steps. The intervals for the mean difference are rounded outwards. The final column gives the extra long-run cost at this capacity, calculated separately from the transition probabilities.}\label{tab:paired}
\centering
\begin{tabular}{@{}lrrrr@{}}
\toprule
Rule & Mean $p$ & Mean $d$ & 99\% interval for mean $p-d$ & Scaled extra cost\\
\midrule
A & $0.727631$ & $0.725681$ & $[0.001877,0.002023]$ & $8.945054$\\
B & $0.000505$ & $0.000466$ & $[-0.000053,0.000130]$ & $0$\\
C & $0.363825$ & $0.362650$ & $[-0.001927,0.004277]$ & $0.315561$\\
\midrule
D & $0.393328$ & $0.392831$ & $[-0.000575,0.001569]$ & $0.474848$\\
E & $0$ & $-0.001998$ & $[-0.001203,0.005199]$ & $2.93\times10^{-8}$\\
\bottomrule
\end{tabular}
\end{table}

We calculated the extra cost separately, without using the measured spill counts. For a real parameter $\lambda$, we multiplied the probability of each surviving transition by $\exp\{\lambda(2J-1)\}$, where $J$ equals one for a revision and zero otherwise. Let $r(\lambda)$ be the Perron root of the resulting matrix. The extra cost of requiring half the steps to be revisions, in units of log probability per step scaled by $b^2$, is
\[
  b^2\bigl[\log r(0)-\inf_{\lambda\in\R}\log r(\lambda)\bigr].
\]
The cost is zero for B at every capacity by Theorem~\ref{tri}. For A and C it was positive at all five capacities.

Rule E illustrates why a zero projection need not imply an exactly zero shortfall at finite capacity. At $b=8$ the observed shortfall was $0.00487$ and the interval for the mean difference was $[-0.00804,-0.00170]$. The forward calculation gave a shortfall of $0.00418$ there and $0.00012$ at $b=64$. Over the same range the scaled extra cost fell from $3.56\times10^{-5}$ to $2.93\times10^{-8}$ for E, while it rose from $0.31048$ to $0.47485$ for D.

\FloatBarrier\Needspace{10\baselineskip}\section{Discussion}\label{discussion}
If a replacement arrives with too little stock to make its first payment, increasing its capacity alone cannot prevent that failure. When supply and demand balance on average, fluctuations can still empty a store. In the critical regime, Theorem~\ref{main} predicts how the cost falls with capacity. Comparing the same system at the same revision rate with and without a readiness requirement isolates the cost of retaining the option to rebuild. Theorem~\ref{future} relates the required stock to a reliability target.

For a fixed number of offers in the opening example, the change count determines total net use before spills when every withdrawal triggers a change. If we reverse the rule at one store, the count instead constrains the difference between the two net uses. This change in what the count measures produces the fivefold difference in leading costs. An experiment could switch that rule while preserving all four transaction probabilities. Relabelling observations alone would test only the calculation.

The resources left after a replacement also affect which systems an observer is likely to encounter later. In the model, the chance of a further handoff depends on the state inherited after the first, including its apparatus, records and stock. In a population, the probability of reaching that first handoff and the time spent in passive service also matter. A design can therefore dominate among systems that have survived for a long time even if a different design is more often in service at a randomly chosen time.

An independent test would fix the boundary, payment order, routes and definition of a revision in advance. It would record stocks and outcome frequencies, interrupt each production mechanism in turn and assess readiness on separately prepared systems. A persistent departure from the scaled rate across capacities, an incorrect reserve threshold or a reversed response to rerouting would then challenge the model.

The paired measurements in Section~\ref{num:spillpairs} show why it matters which store rejects a deposit. The same spill counts predict a shortfall in A and almost none in B because the second store enters with opposite signs in the two rules. The comparison with correlated offers also shows how a small cost can persist at finite capacity even when the projection is zero. A physical test would require measurements under the reference law for the target rate. One would estimate the covariance from all offers before selecting survivors, then measure every rejected amount on surviving histories, including overflow within an operation.
\Needspace{8\baselineskip}

\subsection*{Limitations}
Measurements at one capacity can test a finite prediction but cannot establish the inverse-square law. The cost is a loss in log probability per operation. To derive a work requirement in joules, Section~\ref{sec:worknew} uses an independently specified reverse experiment.\par
Mechanisms with identical joint outcome laws under all allowed interventions are indistinguishable by those experiments (Theorem~\ref{nog}). We test restoration, transfer and renewal separately. In the constructions of Theorem~\ref{emerge}, every prescribed finite number of successful returns has positive probability, yet uninterrupted service forever has probability zero. The counterexample in Section~\ref{competition} and the criterion in Corollary~\ref{tenure} show why a survival advantage alone cannot establish more time in service.\par
The models distinguish a missed service deadline from the loss of the individual. Applying this distinction to living systems requires independent evidence about their boundaries and means of recovery.

\subsection*{Conclusion}
A replacement can take over an indispensable function while leaving the system unable to make another change. Whether another change is possible depends on the apparatus, evidence and resources the successor inherits. In the critical regime, doubling the common storage scale reduces the leading loss in log probability per operation to one quarter. In the two-store example, the coefficient differs fivefold according to which transactions trigger a revision, even though the marginal laws are identical. Under the hypotheses of Theorem~\ref{th:spill}, the projection of rejected deposits identifies when a prescribed revision rate adds to that loss. These predictions apply to any mechanism with the stated transactions and readiness tests. Identifying which mechanism actually enables the next change still requires a physical intervention.
\section{Code and Lean proofs}\label{software}
The core implementation and Lean~4 proofs are available in the
\CodeURL{}.

\bookpart{tables}{Detailed numerical tables}
  {These tables give the counts, estimates and finite predictions behind the comparisons in Part~\ref{part:evidence}.}
  {Several observations can come from the same history. Successive returns form nested events. Measurements of two outcomes from the same starts are paired. Throughout this part, SE denotes the standard error. A dash means that the quantity does not apply or was not estimated.}

\begingroup
\setcounter{table}{0}\renewcommand{\thetable}{T\arabic{table}}\renewcommand{\theHtable}{annex.\arabic{table}}
\setlength{\LTpre}{4pt}\setlength{\LTpost}{8pt}
\setlength{\LTcapwidth}{\linewidth}
\setlength{\LTleft}{\fill}\setlength{\LTright}{\fill}
\newcommand{\datahead}[1]{{\bfseries #1}}

\section{Assembly, interventions and repeated returns}\label{num:assembly}
\noindent Table~\ref{num:formation} measures how the size of an ensemble affects the chance that at least one region completes each event. Each row represents 400 independent ensembles of $n=2^L$ regions, where $L$ is the word length. All three counts in a row refer to the same ensembles. Basal renewal restores the original function. Assessed transfer installs a tested alternative. The final column requires two assessed changes after renewal. Every dose $x$ met the protocol bound $x\le 6$. The exposures were $u/n$ on the basal grid, $u/\sqrt{n}$ on the renewal grid and $2/n^{0.75}$ between the two, where $u$ sets the intensity. Brackets give pointwise 95\% Wilson intervals. At zero successes the Wilson lower limit is exactly zero.\par
\begingroup\fontsize{8.5}{10.8}\selectfont\setlength{\tabcolsep}{2pt}
\renewcommand{\arraystretch}{1.08}
\begin{longtable}{@{\extracolsep{\fill}}rlrrrrr@{}}
\caption{Deposition and first service in the dose experiment.}\label{num:formation}\\
\toprule \datahead{$L$} & \datahead{Grid} & \datahead{$u$} & \datahead{$x$} & \datahead{Basal} & \datahead{Transfer} & \datahead{Two changes} \\\midrule\endfirsthead
\multicolumn{7}{@{}l}{\datahead{Table \thetable}\enspace Deposition and first service in the dose experiment\enspace\emph{(continued)}}\\[4pt]
\toprule \datahead{$L$} & \datahead{Grid} & \datahead{$u$} & \datahead{$x$} & \datahead{Basal} & \datahead{Transfer} & \datahead{Two changes} \\\midrule\endhead
\bottomrule\endfoot\bottomrule\endlastfoot
$5$ & basal & $0.25$ & $0.0078125$ & 17\,$[0.0267\mathord{,}0.067]$ & 0\,$[0\mathord{,}0.00951]$ & 0\,$[0\mathord{,}0.00951]$ \\
$5$ & basal & $1$ & $0.03125$ & 41\,$[0.0765\mathord{,}0.136]$ & 0\,$[0\mathord{,}0.00951]$ & 0\,$[0\mathord{,}0.00951]$ \\
$5$ & basal & $4$ & $0.125$ & 154\,$[0.339\mathord{,}0.434]$ & 12\,$[0.0172\mathord{,}0.0517]$ & 0\,$[0\mathord{,}0.00951]$ \\
$5$ & basal & $12$ & $0.375$ & 306\,$[0.721\mathord{,}0.804]$ & 84\,$[0.173\mathord{,}0.253]$ & 1\,$[0.000441\mathord{,}0.014]$ \\
$5$ & basal & $32$ & $1$ & 374\,$[0.906\mathord{,}0.955]$ & 245\,$[0.564\mathord{,}0.659]$ & 4\,$[0.0039\mathord{,}0.0254]$ \\
\addlinespace[2.25pt]
$5$ & renewal & $0.25$ & $0.0441942$ & 57\,$[0.112\mathord{,}0.18]$ & 1\,$[0.000441\mathord{,}0.014]$ & 0\,$[0\mathord{,}0.00951]$ \\
$5$ & renewal & $1$ & $0.176777$ & 186\,$[0.417\mathord{,}0.514]$ & 19\,$[0.0306\mathord{,}0.073]$ & 0\,$[0\mathord{,}0.00951]$ \\
$5$ & renewal & $4$ & $0.707107$ & 354\,$[0.85\mathord{,}0.913]$ & 181\,$[0.404\mathord{,}0.501]$ & 1\,$[0.000441\mathord{,}0.014]$ \\
$5$ & renewal & $12$ & $2.12132$ & 394\,$[0.968\mathord{,}0.993]$ & 341\,$[0.814\mathord{,}0.884]$ & 11\,$[0.0154\mathord{,}0.0486]$ \\
$5$ & renewal & $32$ & $5.65685$ & 399\,$[0.986\mathord{,}1]$ & 386\,$[0.942\mathord{,}0.979]$ & 18\,$[0.0287\mathord{,}0.07]$ \\
\addlinespace[2.25pt]
$5$ & middle & $2$ & $0.148651$ & 165\,$[0.365\mathord{,}0.461]$ & 16\,$[0.0248\mathord{,}0.064]$ & 1\,$[0.000441\mathord{,}0.014]$ \\
$7$ & basal & $0.25$ & $0.00195312$ & 4\,$[0.0039\mathord{,}0.0254]$ & 0\,$[0\mathord{,}0.00951]$ & 0\,$[0\mathord{,}0.00951]$ \\
$7$ & basal & $1$ & $0.0078125$ & 48\,$[0.0917\mathord{,}0.156]$ & 0\,$[0\mathord{,}0.00951]$ & 0\,$[0\mathord{,}0.00951]$ \\
$7$ & basal & $4$ & $0.03125$ & 154\,$[0.339\mathord{,}0.434]$ & 2\,$[0.00137\mathord{,}0.018]$ & 0\,$[0\mathord{,}0.00951]$ \\
$7$ & basal & $12$ & $0.09375$ & 298\,$[0.7\mathord{,}0.785]$ & 37\,$[0.0679\mathord{,}0.125]$ & 0\,$[0\mathord{,}0.00951]$ \\
\addlinespace[2.25pt]
$7$ & basal & $32$ & $0.25$ & 385\,$[0.939\mathord{,}0.977]$ & 128\,$[0.276\mathord{,}0.367]$ & 1\,$[0.000441\mathord{,}0.014]$ \\
$7$ & renewal & $0.25$ & $0.0220971$ & 104\,$[0.219\mathord{,}0.305]$ & 3\,$[0.00255\mathord{,}0.0218]$ & 0\,$[0\mathord{,}0.00951]$ \\
$7$ & renewal & $1$ & $0.0883883$ & 293\,$[0.687\mathord{,}0.774]$ & 32\,$[0.0572\mathord{,}0.111]$ & 0\,$[0\mathord{,}0.00951]$ \\
$7$ & renewal & $4$ & $0.353553$ & 396\,$[0.975\mathord{,}0.996]$ & 224\,$[0.511\mathord{,}0.608]$ & 8\,$[0.0102\mathord{,}0.039]$ \\
$7$ & renewal & $12$ & $1.06066$ & 400\,$[0.99\mathord{,}1]$ & 398\,$[0.982\mathord{,}0.999]$ & 19\,$[0.0306\mathord{,}0.073]$ \\
\addlinespace[2.25pt]
$7$ & renewal & $32$ & $2.82843$ & 400\,$[0.99\mathord{,}1]$ & 400\,$[0.99\mathord{,}1]$ & 55\,$[0.107\mathord{,}0.175]$ \\
$7$ & middle & $2$ & $0.052556$ & 216\,$[0.491\mathord{,}0.588]$ & 8\,$[0.0102\mathord{,}0.039]$ & 0\,$[0\mathord{,}0.00951]$ \\
$9$ & basal & $0.25$ & $0.000488281$ & 8\,$[0.0102\mathord{,}0.039]$ & 0\,$[0\mathord{,}0.00951]$ & 0\,$[0\mathord{,}0.00951]$ \\
$9$ & basal & $1$ & $0.00195312$ & 39\,$[0.0721\mathord{,}0.131]$ & 1\,$[0.000441\mathord{,}0.014]$ & 0\,$[0\mathord{,}0.00951]$ \\
$9$ & basal & $4$ & $0.0078125$ & 156\,$[0.343\mathord{,}0.439]$ & 3\,$[0.00255\mathord{,}0.0218]$ & 0\,$[0\mathord{,}0.00951]$ \\
\addlinespace[2.25pt]
$9$ & basal & $12$ & $0.0234375$ & 284\,$[0.664\mathord{,}0.752]$ & 8\,$[0.0102\mathord{,}0.039]$ & 0\,$[0\mathord{,}0.00951]$ \\
$9$ & basal & $32$ & $0.0625$ & 390\,$[0.955\mathord{,}0.986]$ & 54\,$[0.105\mathord{,}0.172]$ & 1\,$[0.000441\mathord{,}0.014]$ \\
$9$ & renewal & $0.25$ & $0.0110485$ & 189\,$[0.424\mathord{,}0.521]$ & 3\,$[0.00255\mathord{,}0.0218]$ & 0\,$[0\mathord{,}0.00951]$ \\
$9$ & renewal & $1$ & $0.0441942$ & 375\,$[0.909\mathord{,}0.957]$ & 26\,$[0.0447\mathord{,}0.0935]$ & 1\,$[0.000441\mathord{,}0.014]$ \\
$9$ & renewal & $4$ & $0.176777$ & 400\,$[0.99\mathord{,}1]$ & 233\,$[0.534\mathord{,}0.63]$ & 7\,$[0.0085\mathord{,}0.0357]$ \\
\addlinespace[2.25pt]
$9$ & renewal & $12$ & $0.53033$ & 400\,$[0.99\mathord{,}1]$ & 397\,$[0.978\mathord{,}0.997]$ & 29\,$[0.051\mathord{,}0.102]$ \\
$9$ & renewal & $32$ & $1.41421$ & 400\,$[0.99\mathord{,}1]$ & 400\,$[0.99\mathord{,}1]$ & 100\,$[0.21\mathord{,}0.295]$ \\
$9$ & middle & $2$ & $0.0185814$ & 261\,$[0.605\mathord{,}0.698]$ & 5\,$[0.00535\mathord{,}0.0289]$ & 0\,$[0\mathord{,}0.00951]$ \\
$11$ & basal & $0.25$ & $0.00012207$ & 12\,$[0.0172\mathord{,}0.0517]$ & 0\,$[0\mathord{,}0.00951]$ & 0\,$[0\mathord{,}0.00951]$ \\
$11$ & basal & $1$ & $0.000488281$ & 43\,$[0.0808\mathord{,}0.142]$ & 0\,$[0\mathord{,}0.00951]$ & 0\,$[0\mathord{,}0.00951]$ \\
\addlinespace[2.25pt]
$11$ & basal & $4$ & $0.00195312$ & 151\,$[0.331\mathord{,}0.426]$ & 0\,$[0\mathord{,}0.00951]$ & 0\,$[0\mathord{,}0.00951]$ \\
$11$ & basal & $12$ & $0.00585938$ & 304\,$[0.716\mathord{,}0.799]$ & 1\,$[0.000441\mathord{,}0.014]$ & 0\,$[0\mathord{,}0.00951]$ \\
$11$ & basal & $32$ & $0.015625$ & 392\,$[0.961\mathord{,}0.99]$ & 9\,$[0.0119\mathord{,}0.0422]$ & 0\,$[0\mathord{,}0.00951]$ \\
$11$ & renewal & $0.25$ & $0.00552427$ & 296\,$[0.695\mathord{,}0.781]$ & 2\,$[0.00137\mathord{,}0.018]$ & 0\,$[0\mathord{,}0.00951]$ \\
$11$ & renewal & $1$ & $0.0220971$ & 399\,$[0.986\mathord{,}1]$ & 19\,$[0.0306\mathord{,}0.073]$ & 0\,$[0\mathord{,}0.00951]$ \\
\addlinespace[2.25pt]
$11$ & renewal & $4$ & $0.0883883$ & 400\,$[0.99\mathord{,}1]$ & 245\,$[0.564\mathord{,}0.659]$ & 3\,$[0.00255\mathord{,}0.0218]$ \\
$11$ & renewal & $12$ & $0.265165$ & 400\,$[0.99\mathord{,}1]$ & 399\,$[0.986\mathord{,}1]$ & 28\,$[0.0489\mathord{,}0.0993]$ \\
$11$ & renewal & $32$ & $0.707107$ & 400\,$[0.99\mathord{,}1]$ & 400\,$[0.99\mathord{,}1]$ & 160\,$[0.353\mathord{,}0.449]$ \\
$11$ & middle & $2$ & $0.0065695$ & 315\,$[0.745\mathord{,}0.825]$ & 3\,$[0.00255\mathord{,}0.0218]$ & 0\,$[0\mathord{,}0.00951]$ \\
$13$ & basal & $0.25$ & $3.05176\mathord{\times}10^{-5}$ & 13\,$[0.0191\mathord{,}0.0548]$ & 0\,$[0\mathord{,}0.00951]$ & 0\,$[0\mathord{,}0.00951]$ \\
\addlinespace[2.25pt]
$13$ & basal & $1$ & $0.00012207$ & 38\,$[0.07\mathord{,}0.128]$ & 0\,$[0\mathord{,}0.00951]$ & 0\,$[0\mathord{,}0.00951]$ \\
$13$ & basal & $4$ & $0.000488281$ & 161\,$[0.356\mathord{,}0.451]$ & 1\,$[0.000441\mathord{,}0.014]$ & 0\,$[0\mathord{,}0.00951]$ \\
$13$ & basal & $12$ & $0.00146484$ & 304\,$[0.716\mathord{,}0.799]$ & 0\,$[0\mathord{,}0.00951]$ & 0\,$[0\mathord{,}0.00951]$ \\
$13$ & basal & $32$ & $0.00390625$ & 389\,$[0.951\mathord{,}0.985]$ & 3\,$[0.00255\mathord{,}0.0218]$ & 0\,$[0\mathord{,}0.00951]$ \\
$13$ & renewal & $0.25$ & $0.00276214$ & 378\,$[0.918\mathord{,}0.963]$ & 2\,$[0.00137\mathord{,}0.018]$ & 0\,$[0\mathord{,}0.00951]$ \\
\addlinespace[2.25pt]
$13$ & renewal & $1$ & $0.0110485$ & 400\,$[0.99\mathord{,}1]$ & 25\,$[0.0427\mathord{,}0.0906]$ & 0\,$[0\mathord{,}0.00951]$ \\
$13$ & renewal & $4$ & $0.0441942$ & 400\,$[0.99\mathord{,}1]$ & 250\,$[0.577\mathord{,}0.671]$ & 3\,$[0.00255\mathord{,}0.0218]$ \\
$13$ & renewal & $12$ & $0.132583$ & 400\,$[0.99\mathord{,}1]$ & 400\,$[0.99\mathord{,}1]$ & 36\,$[0.0657\mathord{,}0.122]$ \\
$13$ & renewal & $32$ & $0.353553$ & 400\,$[0.99\mathord{,}1]$ & 400\,$[0.99\mathord{,}1]$ & 182\,$[0.407\mathord{,}0.504]$ \\
$13$ & middle & $2$ & $0.00232267$ & 354\,$[0.85\mathord{,}0.913]$ & 0\,$[0\mathord{,}0.00951]$ & 0\,$[0\mathord{,}0.00951]$ \\
\end{longtable}\endgroup
\Needspace{202pt}
\noindent Table~\ref{num:controllers} follows each intervention from the initial draw to survival and readiness for another trial. The first letter of each set code identifies known fixtures (A), paid discovery at a common precision (R) or paid discovery with separate precision targets (I). The second identifies the catalytic wall (C) or the exchange pair (X). Program M uses the learned prediction. Program P adds a physical trial on fresh material before deciding. For a ready start, the sign identifies the installed state. The pooled totals already include the separate counts for stays and reversals. The cue comparison varies both the signal (quiet or threat) and the records kept (both or stable only). The numbered joint settings are those of Table~\ref{d:tab:U96}. A switch position is the fraction of the block completed before a forced change. Each count uses the row's $N$ attempts, including failures. A zero can indicate an absent channel.\par
The Live column counts trials that reach the decision port. Action and Fresh give the numbers of updates and successful installations of new records, respectively. Charge counts trials with power for refresh. A trial enters the Miss column if it fails to reach the port or if the underlying binary decision there differs from the reversal indicator. For Direct, the decision is always zero on a live trial. All 4,000 catalytic Direct trials with known fixtures reached the port, so the 2,037 reversals account for all 2,037 misses. Withholding or inverting the displayed bit or locking release leaves the underlying decision used for scoring unchanged. Locked permits the catalytic pulse, whereas No spare blocks promotion. Moved counts role changes and Handoff counts those followed by survival. Isolation prevents transfers between the members of an exchange pair. Repeated use pools attempts over successive periods. The 4,000-trial controller comparisons use matched draws. For example, among the 4,000 catalytic trials with known fixtures, disabling renewal leaves 3,303 survivors but only 1,622 funded returns. The difference measures how often survivors lack the resources or apparatus for the next trial.\par
\begingroup\fontsize{8.6}{10.9}\selectfont\setlength{\tabcolsep}{2pt}
\renewcommand{\arraystretch}{1.08}
\begin{longtable}{@{\extracolsep{\fill}}llrrrrrrrrrr@{}}
\caption{Interventions and funded returns.}\label{num:controllers}\\
\toprule \datahead{Set} & \datahead{Sample} & \datahead{$N$} & \datahead{Live} & \datahead{Action} & \datahead{Fresh} & \datahead{Handoff} & \datahead{Moved} & \datahead{Charge} & \datahead{Miss} & \datahead{Survive} & \datahead{Funded} \\\midrule\endfirsthead
\multicolumn{12}{@{}l}{\datahead{Table \thetable}\enspace Interventions and funded returns\enspace\emph{(continued)}}\\[4pt]
\toprule \datahead{Set} & \datahead{Sample} & \datahead{$N$} & \datahead{Live} & \datahead{Action} & \datahead{Fresh} & \datahead{Handoff} & \datahead{Moved} & \datahead{Charge} & \datahead{Miss} & \datahead{Survive} & \datahead{Funded} \\\midrule\endhead
\bottomrule\endfoot\bottomrule\endlastfoot
AC & Ready $+$, stay & $2500$ & $2500$ & $0$ & $0$ & $0$ & $0$ & $2500$ & $0$ & $1997$ & $1997$ \\
AC & Ready stay & $5000$ & $5000$ & $0$ & $0$ & $0$ & $0$ & $5000$ & $0$ & $4030$ & $4030$ \\
AC & Ready (all) & $10000$ & $10000$ & $5000$ & $4111$ & $4111$ & $5000$ & $10000$ & $0$ & $8141$ & $8141$ \\
AC & Ready $+$, reversal & $2500$ & $2500$ & $2500$ & $2054$ & $2054$ & $2500$ & $2500$ & $0$ & $2054$ & $2054$ \\
AC & Ready reversal & $5000$ & $5000$ & $5000$ & $4111$ & $4111$ & $5000$ & $5000$ & $0$ & $4111$ & $4111$ \\
\addlinespace[2.25pt]
AC & Ready $-$, stay & $2500$ & $2500$ & $0$ & $0$ & $0$ & $0$ & $2500$ & $0$ & $2033$ & $2033$ \\
AC & Ready $-$, reversal & $2500$ & $2500$ & $2500$ & $2057$ & $2057$ & $2500$ & $2500$ & $0$ & $2057$ & $2057$ \\
AC & Repeated M & $13775$ & $13775$ & $6907$ & $5605$ & $5605$ & $6907$ & $13775$ & $0$ & $11192$ & $11192$ \\
\end{longtable}\endgroup
\Needspace{438pt}
\noindent Table~\ref{num:ordered} shows how many members of each initial cohort complete successive returns. Column $k$ counts the starts that completed all of the first $k$ returns. Each fraction uses the initial cohort size $N$, including starts that failed earlier. Brackets give pointwise 95\% Wilson intervals. The isolated and fully informed solo controls separate the effect of exchanging resources from that of knowing the correct action.\par
\begingroup\fontsize{8.1}{10.3}\selectfont\setlength{\tabcolsep}{2pt}
\renewcommand{\arraystretch}{1.08}
\begin{longtable}{@{\extracolsep{\fill}}llrrrrrr@{}}
\caption{Consecutive returns.}\label{num:ordered}\\
\toprule \datahead{Set} & \datahead{Rule} & \datahead{$N$} & \datahead{1} & \datahead{2} & \datahead{3} & \datahead{4} & \datahead{5} \\\midrule\endfirsthead
\multicolumn{8}{@{}l}{\datahead{Table \thetable}\enspace Consecutive returns\enspace\emph{(continued)}}\\[4pt]
\toprule \datahead{Set} & \datahead{Rule} & \datahead{$N$} & \datahead{1} & \datahead{2} & \datahead{3} & \datahead{4} & \datahead{5} \\\midrule\endhead
\bottomrule\endfoot\bottomrule\endlastfoot
AC & M & $4000$ & \shortstack{3217\\$[0.792\mathord{,}0.816]$} & \shortstack{2654\\$[0.649\mathord{,}0.678]$} & \shortstack{2146\\$[0.521\mathord{,}0.552]$} & \shortstack{1758\\$[0.424\mathord{,}0.455]$} & \shortstack{1417\\$[0.34\mathord{,}0.369]$} \\[3pt]
AC & P & $4000$ & \shortstack{2793\\$[0.684\mathord{,}0.712]$} & \shortstack{1919\\$[0.464\mathord{,}0.495]$} & \shortstack{1317\\$[0.315\mathord{,}0.344]$} & \shortstack{875\\$[0.206\mathord{,}0.232]$} & \shortstack{615\\$[0.143\mathord{,}0.165]$} \\[3pt]
AX & M & $4000$ & \shortstack{3807\\$[0.945\mathord{,}0.958]$} & \shortstack{3598\\$[0.89\mathord{,}0.908]$} & \shortstack{3420\\$[0.844\mathord{,}0.866]$} & \shortstack{3262\\$[0.803\mathord{,}0.827]$} & \shortstack{3103\\$[0.763\mathord{,}0.788]$} \\[3pt]
AX & P & $4000$ & \shortstack{3279\\$[0.808\mathord{,}0.831]$} & \shortstack{2670\\$[0.653\mathord{,}0.682]$} & \shortstack{2156\\$[0.524\mathord{,}0.554]$} & \shortstack{1743\\$[0.42\mathord{,}0.451]$} & \shortstack{1379\\$[0.33\mathord{,}0.36]$} \\[3pt]
AX & isolated & $4000$ & \shortstack{1984\\$[0.481\mathord{,}0.511]$} & \shortstack{1010\\$[0.239\mathord{,}0.266]$} & \shortstack{520\\$[0.12\mathord{,}0.141]$} & \shortstack{258\\$[0.0573\mathord{,}0.0725]$} & \shortstack{135\\$[0.0286\mathord{,}0.0398]$} \\[3pt]
\addlinespace[2.25pt]
AX & solo oracle & $4000$ & \shortstack{1984\\$[0.481\mathord{,}0.511]$} & \shortstack{1010\\$[0.239\mathord{,}0.266]$} & \shortstack{520\\$[0.12\mathord{,}0.141]$} & \shortstack{258\\$[0.0573\mathord{,}0.0725]$} & \shortstack{135\\$[0.0286\mathord{,}0.0398]$} \\[3pt]
RC & M & $4000$ & \shortstack{3324\\$[0.819\mathord{,}0.842]$} & \shortstack{2743\\$[0.671\mathord{,}0.7]$} & \shortstack{2247\\$[0.546\mathord{,}0.577]$} & \shortstack{1856\\$[0.449\mathord{,}0.479]$} & \shortstack{1486\\$[0.357\mathord{,}0.387]$} \\[3pt]
RC & P & $4000$ & \shortstack{2830\\$[0.693\mathord{,}0.721]$} & \shortstack{1904\\$[0.461\mathord{,}0.491]$} & \shortstack{1339\\$[0.32\mathord{,}0.35]$} & \shortstack{950\\$[0.225\mathord{,}0.251]$} & \shortstack{656\\$[0.153\mathord{,}0.176]$} \\[3pt]
RX & M & $4000$ & \shortstack{3816\\$[0.947\mathord{,}0.96]$} & \shortstack{3633\\$[0.899\mathord{,}0.917]$} & \shortstack{3476\\$[0.858\mathord{,}0.879]$} & \shortstack{3282\\$[0.808\mathord{,}0.832]$} & \shortstack{3140\\$[0.772\mathord{,}0.797]$} \\[3pt]
RX & P & $4000$ & \shortstack{3251\\$[0.8\mathord{,}0.825]$} & \shortstack{2641\\$[0.645\mathord{,}0.675]$} & \shortstack{2113\\$[0.513\mathord{,}0.544]$} & \shortstack{1738\\$[0.419\mathord{,}0.45]$} & \shortstack{1397\\$[0.335\mathord{,}0.364]$} \\[3pt]
\addlinespace[2.25pt]
RX & isolated & $4000$ & \shortstack{1984\\$[0.481\mathord{,}0.511]$} & \shortstack{1010\\$[0.239\mathord{,}0.266]$} & \shortstack{520\\$[0.12\mathord{,}0.141]$} & \shortstack{258\\$[0.0573\mathord{,}0.0725]$} & \shortstack{135\\$[0.0286\mathord{,}0.0398]$} \\[3pt]
RX & solo oracle & $4000$ & \shortstack{1984\\$[0.481\mathord{,}0.511]$} & \shortstack{1010\\$[0.239\mathord{,}0.266]$} & \shortstack{520\\$[0.12\mathord{,}0.141]$} & \shortstack{258\\$[0.0573\mathord{,}0.0725]$} & \shortstack{135\\$[0.0286\mathord{,}0.0398]$} \\[3pt]
\end{longtable}\endgroup
\Needspace{202pt}
\noindent Table~\ref{num:joined} includes the chance of reaching the first decision. At $r=0$ a success means that commissioning finished. At $r>0$ at least one of the eligible walls must complete commissioning and $r$ matched returns on its own lanes. From an initial positive tip, each set uses the first $r$ signs of $-,+,-,+,-$. Each counted return requires a handoff to the opposite sign on the same wall. Across the three implementations, all 1,077 matched steps include that handoff. These are repeated observations on the same 130 eligible walls. Table~\ref{num:five} uses a separate cohort for its five-change test. The set codes A, R and I have the meanings given in Table~\ref{num:controllers}. The denominator includes every assigned ensemble. Intervals are pointwise 95\%. The last column multiplies the observed fraction by $2^{-r}$ to include the probability of the required sequence of signs.\par
\begingroup\fontsize{9.2}{11.7}\selectfont\setlength{\tabcolsep}{2.25pt}
\renewcommand{\arraystretch}{1.08}
\begin{longtable}{@{\extracolsep{\fill}}lrrrrrrr@{}}
\caption{From commissioning to renewed operation.}\label{num:joined}\\
\toprule \datahead{Set} & \datahead{$L$} & \datahead{Lanes} & \datahead{$r$} & \datahead{Count} & \datahead{Fraction} & \datahead{Interval} & \datahead{Weighted} \\\midrule\endfirsthead
\multicolumn{8}{@{}l}{\datahead{Table \thetable}\enspace From commissioning to renewed operation\enspace\emph{(continued)}}\\[4pt]
\toprule \datahead{Set} & \datahead{$L$} & \datahead{Lanes} & \datahead{$r$} & \datahead{Count} & \datahead{Fraction} & \datahead{Interval} & \datahead{Weighted} \\\midrule\endhead
\bottomrule\endfoot\bottomrule\endlastfoot
A & $5$ & $16$ & $0$ & 11/30 & $0.366667$ & $[0.21874\mathord{,}0.54486]$ & $0.366667$ \\
A & $5$ & $16$ & $1$ & 10/30 & $0.333333$ & $[0.1923\mathord{,}0.5122]$ & $0.166667$ \\
A & $5$ & $16$ & $2$ & 9/30 & $0.3$ & $[0.16665\mathord{,}0.47876]$ & $0.075$ \\
A & $5$ & $16$ & $3$ & 9/30 & $0.3$ & $[0.16665\mathord{,}0.47876]$ & $0.0375$ \\
A & $5$ & $16$ & $4$ & 4/30 & $0.133333$ & $[0.053097\mathord{,}0.29681]$ & $0.00833333$ \\
\addlinespace[2.25pt]
A & $5$ & $16$ & $5$ & 3/30 & $0.1$ & $[0.0346\mathord{,}0.25621]$ & $0.003125$ \\
A & $8$ & $56$ & $0$ & 28/30 & $0.933333$ & $[0.78677\mathord{,}0.98152]$ & $0.933333$ \\
A & $8$ & $56$ & $1$ & 25/30 & $0.833333$ & $[0.66436\mathord{,}0.92663]$ & $0.416667$ \\
A & $8$ & $56$ & $2$ & 24/30 & $0.8$ & $[0.62694\mathord{,}0.90495]$ & $0.2$ \\
A & $8$ & $56$ & $3$ & 22/30 & $0.733333$ & $[0.55552\mathord{,}0.85817]$ & $0.0916667$ \\
\addlinespace[2.25pt]
A & $8$ & $56$ & $4$ & 18/30 & $0.6$ & $[0.4232\mathord{,}0.75409]$ & $0.0375$ \\
A & $8$ & $56$ & $5$ & 18/30 & $0.6$ & $[0.4232\mathord{,}0.75409]$ & $0.01875$ \\
A & $11$ & $58$ & $0$ & 24/30 & $0.8$ & $[0.62694\mathord{,}0.90495]$ & $0.8$ \\
A & $11$ & $58$ & $1$ & 21/30 & $0.7$ & $[0.52124\mathord{,}0.83335]$ & $0.35$ \\
A & $11$ & $58$ & $2$ & 19/30 & $0.633333$ & $[0.45514\mathord{,}0.78126]$ & $0.158333$ \\
\addlinespace[2.25pt]
A & $11$ & $58$ & $3$ & 17/30 & $0.566667$ & $[0.39197\mathord{,}0.72623]$ & $0.0708333$ \\
A & $11$ & $58$ & $4$ & 15/30 & $0.5$ & $[0.33154\mathord{,}0.66846]$ & $0.03125$ \\
A & $11$ & $58$ & $5$ & 14/30 & $0.466667$ & $[0.30232\mathord{,}0.63858]$ & $0.0145833$ \\
R & $5$ & $16$ & $0$ & 11/30 & $0.366667$ & $[0.21874\mathord{,}0.54486]$ & $0.366667$ \\
R & $5$ & $16$ & $1$ & 9/30 & $0.3$ & $[0.16665\mathord{,}0.47876]$ & $0.15$ \\
\addlinespace[2.25pt]
R & $5$ & $16$ & $2$ & 7/30 & $0.233333$ & $[0.11792\mathord{,}0.40928]$ & $0.0583333$ \\
R & $5$ & $16$ & $3$ & 7/30 & $0.233333$ & $[0.11792\mathord{,}0.40928]$ & $0.0291667$ \\
R & $5$ & $16$ & $4$ & 6/30 & $0.2$ & $[0.095051\mathord{,}0.37306]$ & $0.0125$ \\
R & $5$ & $16$ & $5$ & 5/30 & $0.166667$ & $[0.073365\mathord{,}0.33564]$ & $0.00520833$ \\
R & $8$ & $56$ & $0$ & 28/30 & $0.933333$ & $[0.78677\mathord{,}0.98152]$ & $0.933333$ \\
\addlinespace[2.25pt]
R & $8$ & $56$ & $1$ & 26/30 & $0.866667$ & $[0.70319\mathord{,}0.9469]$ & $0.433333$ \\
R & $8$ & $56$ & $2$ & 23/30 & $0.766667$ & $[0.59072\mathord{,}0.88208]$ & $0.191667$ \\
R & $8$ & $56$ & $3$ & 19/30 & $0.633333$ & $[0.45514\mathord{,}0.78126]$ & $0.0791667$ \\
R & $8$ & $56$ & $4$ & 18/30 & $0.6$ & $[0.4232\mathord{,}0.75409]$ & $0.0375$ \\
R & $8$ & $56$ & $5$ & 17/30 & $0.566667$ & $[0.39197\mathord{,}0.72623]$ & $0.0177083$ \\
\addlinespace[2.25pt]
R & $11$ & $58$ & $0$ & 24/30 & $0.8$ & $[0.62694\mathord{,}0.90495]$ & $0.8$ \\
R & $11$ & $58$ & $1$ & 21/30 & $0.7$ & $[0.52124\mathord{,}0.83335]$ & $0.35$ \\
R & $11$ & $58$ & $2$ & 20/30 & $0.666667$ & $[0.4878\mathord{,}0.8077]$ & $0.166667$ \\
R & $11$ & $58$ & $3$ & 19/30 & $0.633333$ & $[0.45514\mathord{,}0.78126]$ & $0.0791667$ \\
R & $11$ & $58$ & $4$ & 17/30 & $0.566667$ & $[0.39197\mathord{,}0.72623]$ & $0.0354167$ \\
\addlinespace[2.25pt]
R & $11$ & $58$ & $5$ & 15/30 & $0.5$ & $[0.33154\mathord{,}0.66846]$ & $0.015625$ \\
I & $5$ & $16$ & $0$ & 11/30 & $0.366667$ & $[0.21874\mathord{,}0.54486]$ & $0.366667$ \\
I & $5$ & $16$ & $1$ & 10/30 & $0.333333$ & $[0.1923\mathord{,}0.5122]$ & $0.166667$ \\
I & $5$ & $16$ & $2$ & 8/30 & $0.266667$ & $[0.14183\mathord{,}0.44448]$ & $0.0666667$ \\
I & $5$ & $16$ & $3$ & 7/30 & $0.233333$ & $[0.11792\mathord{,}0.40928]$ & $0.0291667$ \\
\addlinespace[2.25pt]
I & $5$ & $16$ & $4$ & 3/30 & $0.1$ & $[0.0346\mathord{,}0.25621]$ & $0.00625$ \\
I & $5$ & $16$ & $5$ & 3/30 & $0.1$ & $[0.0346\mathord{,}0.25621]$ & $0.003125$ \\
I & $8$ & $56$ & $0$ & 28/30 & $0.933333$ & $[0.78677\mathord{,}0.98152]$ & $0.933333$ \\
I & $8$ & $56$ & $1$ & 27/30 & $0.9$ & $[0.74379\mathord{,}0.9654]$ & $0.45$ \\
I & $8$ & $56$ & $2$ & 24/30 & $0.8$ & $[0.62694\mathord{,}0.90495]$ & $0.2$ \\
\addlinespace[2.25pt]
I & $8$ & $56$ & $3$ & 17/30 & $0.566667$ & $[0.39197\mathord{,}0.72623]$ & $0.0708333$ \\
I & $8$ & $56$ & $4$ & 15/30 & $0.5$ & $[0.33154\mathord{,}0.66846]$ & $0.03125$ \\
I & $8$ & $56$ & $5$ & 13/30 & $0.433333$ & $[0.27377\mathord{,}0.60803]$ & $0.0135417$ \\
I & $11$ & $58$ & $0$ & 24/30 & $0.8$ & $[0.62694\mathord{,}0.90495]$ & $0.8$ \\
I & $11$ & $58$ & $1$ & 21/30 & $0.7$ & $[0.52124\mathord{,}0.83335]$ & $0.35$ \\
\addlinespace[2.25pt]
I & $11$ & $58$ & $2$ & 20/30 & $0.666667$ & $[0.4878\mathord{,}0.8077]$ & $0.166667$ \\
I & $11$ & $58$ & $3$ & 18/30 & $0.6$ & $[0.4232\mathord{,}0.75409]$ & $0.075$ \\
I & $11$ & $58$ & $4$ & 17/30 & $0.566667$ & $[0.39197\mathord{,}0.72623]$ & $0.0354167$ \\
I & $11$ & $58$ & $5$ & 15/30 & $0.5$ & $[0.33154\mathord{,}0.66846]$ & $0.015625$ \\
\end{longtable}\endgroup
\clearpage
\section{Finite predictions and scaling}\label{num:scaling}
\noindent Table~\ref{num:primary} compares each measured quantity with a finite calculation. Within each setting, the measurements share the same starts. Asterisks identify the 27 finite predictions that lie outside their respective unrounded intervals. All comparisons met the separate tolerances in Section~\ref{d:S:loss}. In the early-supply cases, the order of payments guarantees survival. With no observed failures, the estimated standard error can be zero even when failure is possible. At setting 086, the finite prediction for weighted survival is strictly below one but rounds to one in the table.\par
The coefficients $C_0$, $C_a$ and $C_b$ give the scaled log loss for service alone and for the two prices associated with changes and changes with a fresh receipt. The tail rows apply the corresponding count threshold directly. In the physical models, weighted survival and tail masses are divided by $R^n$, with $R$ the unrestricted service factor and $n$ the age. In settings 090--095, both the tail masses and the joint survival mass include entry and use this normalisation. Formation and commissioning are ordinary probabilities. In the first period, $Y$ is net use, $J_a$ indicates a change and $J_b$ indicates a change with a fresh receipt. The second moment of $Y$ equals its variance at zero mean. The supply slope uses paired observations. For the four-period tests, C denotes the catalytic wall and X the exchange pair. The first row for each system requires four successes. The next two rows additionally require at least one change and at least one change with a fresh receipt, respectively. Mean counts include early stops. For the size mixtures, the number following a statistic gives the age. The 25\% band is centred on the predicted capacity.\par
\begingroup\fontsize{9}{11.4}\selectfont\setlength{\tabcolsep}{2.4pt}
\renewcommand{\arraystretch}{1.08}
\begin{longtable}{@{\extracolsep{\fill}}rlrrrrrr@{}}
\caption{Finite predictions and measurements.}\label{num:primary}\\
\toprule \datahead{Setting} & \datahead{Observable} & \datahead{$N$} & \datahead{Measured} & \datahead{Finite} & \datahead{SE} & \datahead{Lower} & \datahead{Upper} \\\midrule\endfirsthead
\multicolumn{8}{@{}l}{\datahead{Table \thetable}\enspace Finite predictions and measurements\enspace\emph{(continued)}}\\[4pt]
\toprule \datahead{Setting} & \datahead{Observable} & \datahead{$N$} & \datahead{Measured} & \datahead{Finite} & \datahead{SE} & \datahead{Lower} & \datahead{Upper} \\\midrule\endhead
\bottomrule\endfoot\bottomrule\endlastfoot
$000$ & $C_0$ & $262144$ & $0.878266$ & $0.878467$ & $0.003852$ & $0.870562$ & $0.88597$ \\
$000$ & $C_a$ & $262144$ & $0.878266$ & $0.878467$ & $0.003852$ & $0.870562$ & $0.88597$ \\
$000$ & Tail $a$ & $262144$ & $0.13443$ & $0.134111$ & $0.0006662$ & $0.133126$ & $0.135742$ \\
001$^{*}$ & $C_0$ & $262144$ & $1.04353$ & $1.03238$ & $0.003883$ & $1.03576$ & $1.0513$ \\
001$^{*}$ & $C_a$ & $262144$ & $1.04353$ & $1.03238$ & $0.003883$ & $1.03576$ & $1.0513$ \\
\addlinespace[2.25pt]
$001$ & Tail $a$ & $262144$ & $0.122852$ & $0.124063$ & $0.0006411$ & $0.121598$ & $0.124115$ \\
$002$ & $C_0$ & $262144$ & $1.12505$ & $1.12586$ & $0.004605$ & $1.11585$ & $1.13426$ \\
$002$ & $C_a$ & $262144$ & $1.12505$ & $1.12586$ & $0.004605$ & $1.11585$ & $1.13426$ \\
\end{longtable}\endgroup
\Needspace{202pt}
\noindent Table~\ref{num:scale} separates the effects of observation time and storage capacity. Each row fixes the capacity $B$ and either the correlation $\rho$ or the physical system. The window loss is calculated from matrix powers at the two ages shown. The rows labelled mass, turn and fresh correspond to $C_0$, $C_a$ and $C_b$ in Table~\ref{num:primary}. The root gives the long-time loss at the same capacity. Both use the units of the limiting coefficient. Comparing the window with the root isolates the effect of age. Comparing the root with the limit isolates the effect of capacity. The last column gives the finite factor per operation.\par
\begingroup\fontsize{9.2}{11.7}\selectfont\setlength{\tabcolsep}{2.25pt}
\renewcommand{\arraystretch}{1.08}
\begin{longtable}{@{\extracolsep{\fill}}rllrrrrrr@{}}
\caption{From finite windows to limiting costs.}\label{num:scale}\\
\toprule \datahead{Setting} & \datahead{Plant or $\rho$} & \datahead{Mark} & \datahead{$B$} & \datahead{Ages} & \datahead{Window} & \datahead{Root loss} & \datahead{Limit} & \datahead{Factor} \\\midrule\endfirsthead
\multicolumn{9}{@{}l}{\datahead{Table \thetable}\enspace From finite windows to limiting costs\enspace\emph{(continued)}}\\[4pt]
\toprule \datahead{Setting} & \datahead{Plant or $\rho$} & \datahead{Mark} & \datahead{$B$} & \datahead{Ages} & \datahead{Window} & \datahead{Root loss} & \datahead{Limit} & \datahead{Factor} \\\midrule\endhead
\bottomrule\endfoot\bottomrule\endlastfoot
$000$ & $0.0$ & mass & $8$ & 65--113 & $0.8784668$ & $0.8788837$ & $1.233701$ & $0.9863613$ \\
$000$ & $0.0$ & turn & $8$ & 65--113 & $0.8784668$ & $0.8788837$ & $1.233701$ & $0.9863613$ \\
$001$ & $0.0$ & mass & $16$ & 231--405 & $1.032378$ & $1.032661$ & $1.233701$ & $0.9959743$ \\
$001$ & $0.0$ & turn & $16$ & 231--405 & $1.032378$ & $1.032661$ & $1.233701$ & $0.9959743$ \\
$002$ & $0.0$ & mass & $32$ & 871--1525 & $1.125865$ & $1.126106$ & $1.233701$ & $0.9989009$ \\
\addlinespace[2.25pt]
$002$ & $0.0$ & turn & $32$ & 871--1525 & $1.125865$ & $1.126106$ & $1.233701$ & $0.9989009$ \\
$003$ & $0.0$ & mass & $64$ & 3380--5915 & $1.177732$ & $1.177955$ & $1.233701$ & $0.9997125$ \\
$003$ & $0.0$ & turn & $64$ & 3380--5915 & $1.177732$ & $1.177955$ & $1.233701$ & $0.9997125$ \\
$005$ & $0.35$ & mass & $8$ & 65--113 & $0.8784668$ & $0.8788837$ & $1.233701$ & $0.9863613$ \\
$005$ & $0.35$ & turn & $8$ & 65--113 & $0.9259301$ & $0.9264054$ & $1.29983$ & $0.9856292$ \\
\addlinespace[2.25pt]
$006$ & $0.35$ & mass & $16$ & 231--405 & $1.032378$ & $1.032661$ & $1.233701$ & $0.9959743$ \\
$006$ & $0.35$ & turn & $16$ & 231--405 & $1.087842$ & $1.088155$ & $1.29983$ & $0.9957584$ \\
$007$ & $0.35$ & mass & $32$ & 871--1525 & $1.125865$ & $1.126106$ & $1.233701$ & $0.9989009$ \\
$007$ & $0.35$ & turn & $32$ & 871--1525 & $1.186245$ & $1.18651$ & $1.29983$ & $0.998842$ \\
$008$ & $0.35$ & mass & $64$ & 3380--5915 & $1.177732$ & $1.177955$ & $1.233701$ & $0.9997125$ \\
\addlinespace[2.25pt]
$008$ & $0.35$ & turn & $64$ & 3380--5915 & $1.240864$ & $1.241108$ & $1.29983$ & $0.999697$ \\
$010$ & $0.6$ & mass & $8$ & 65--113 & $0.8784668$ & $0.8788837$ & $1.233701$ & $0.9863613$ \\
$010$ & $0.6$ & turn & $8$ & 65--113 & $1.044577$ & $1.045224$ & $1.465513$ & $0.983801$ \\
$011$ & $0.6$ & mass & $16$ & 231--405 & $1.032378$ & $1.032661$ & $1.233701$ & $0.9959743$ \\
$011$ & $0.6$ & turn & $16$ & 231--405 & $1.226717$ & $1.227108$ & $1.465513$ & $0.9952181$ \\
\addlinespace[2.25pt]
$012$ & $0.6$ & mass & $32$ & 871--1525 & $1.125865$ & $1.126106$ & $1.233701$ & $0.9989009$ \\
$012$ & $0.6$ & turn & $32$ & 871--1525 & $1.3375$ & $1.337823$ & $1.465513$ & $0.9986944$ \\
$013$ & $0.6$ & mass & $64$ & 3380--5915 & $1.177732$ & $1.177955$ & $1.233701$ & $0.9997125$ \\
$013$ & $0.6$ & turn & $64$ & 3380--5915 & $1.399031$ & $1.399327$ & $1.465513$ & $0.9996584$ \\
$015$ & $0.8$ & mass & $8$ & 65--113 & $0.8784668$ & $0.8788837$ & $1.233701$ & $0.9863613$ \\
\addlinespace[2.25pt]
$015$ & $0.8$ & turn & $8$ & 65--113 & $1.271371$ & $1.272493$ & $1.784165$ & $0.9803137$ \\
$016$ & $0.8$ & mass & $16$ & 231--405 & $1.032378$ & $1.032661$ & $1.233701$ & $0.9959743$ \\
$016$ & $0.8$ & turn & $16$ & 231--405 & $1.493356$ & $1.493914$ & $1.784165$ & $0.9941814$ \\
$017$ & $0.8$ & mass & $32$ & 871--1525 & $1.125865$ & $1.126106$ & $1.233701$ & $0.9989009$ \\
$017$ & $0.8$ & turn & $32$ & 871--1525 & $1.628279$ & $1.628707$ & $1.784165$ & $0.9984107$ \\
\addlinespace[2.25pt]
$018$ & $0.8$ & mass & $64$ & 3380--5915 & $1.177732$ & $1.177955$ & $1.233701$ & $0.9997125$ \\
$018$ & $0.8$ & turn & $64$ & 3380--5915 & $1.703202$ & $1.703586$ & $1.784165$ & $0.9995842$ \\
$020$ & $0.95$ & mass & $8$ & 65--113 & $0.8784668$ & $0.8788837$ & $1.233701$ & $0.9863613$ \\
$020$ & $0.95$ & turn & $8$ & 65--113 & $1.790409$ & $1.794256$ & $2.529196$ & $0.9723541$ \\
$021$ & $0.95$ & mass & $16$ & 231--405 & $1.032378$ & $1.032661$ & $1.233701$ & $0.9959743$ \\
\addlinespace[2.25pt]
$021$ & $0.95$ & turn & $16$ & 231--405 & $2.113069$ & $2.11422$ & $2.529196$ & $0.9917753$ \\
$022$ & $0.95$ & mass & $32$ & 871--1525 & $1.125865$ & $1.126106$ & $1.233701$ & $0.9989009$ \\
$022$ & $0.95$ & turn & $32$ & 871--1525 & $2.307158$ & $2.307755$ & $2.529196$ & $0.9977489$ \\
$023$ & $0.95$ & mass & $64$ & 3380--5915 & $1.177732$ & $1.177955$ & $1.233701$ & $0.9997125$ \\
$023$ & $0.95$ & turn & $64$ & 3380--5915 & $2.414226$ & $2.414675$ & $2.529196$ & $0.9994107$ \\
\addlinespace[2.25pt]
$025$ & $1.0$ & mass & $8$ & 50--100 & $0.8778856$ & $0.8788837$ & $1.233701$ & $0.9863613$ \\
$025$ & $1.0$ & turn & $8$ & 50--100 & $3.211635$ & $3.211635$ & $4.934802$ & $0.9510565$ \\
$026$ & $1.0$ & mass & $16$ & 162--324 & $1.030126$ & $1.032661$ & $1.233701$ & $0.9959743$ \\
$026$ & $1.0$ & turn & $16$ & 162--324 & $3.919061$ & $3.919061$ & $4.934802$ & $0.9848078$ \\
$027$ & $1.0$ & mass & $32$ & 578--1156 & $1.122556$ & $1.126106$ & $1.233701$ & $0.9989009$ \\
\addlinespace[2.25pt]
$027$ & $1.0$ & turn & $32$ & 578--1156 & $4.377547$ & $4.377547$ & $4.934802$ & $0.9957342$ \\
$028$ & $1.0$ & mass & $64$ & 2178--4356 & $1.173824$ & $1.177955$ & $1.233701$ & $0.9997125$ \\
$028$ & $1.0$ & turn & $64$ & 2178--4356 & $4.642008$ & $4.642008$ & $4.934802$ & $0.9988673$ \\
$030$ & bearing & mass & $8$ & 140--253 & $0.3535844$ & $0.3537851$ & $0.5721592$ & $0.6531634$ \\
$030$ & bearing & turn & $8$ & 140--253 & $0.3770658$ & $0.377287$ & $0.6057948$ & $0.6529236$ \\
\addlinespace[2.25pt]
$030$ & bearing & fresh & $8$ & 140--253 & $0.353592$ & $0.3537929$ & $0.5721592$ & $0.6531633$ \\
$031$ & bearing & mass & $16$ & 499--904 & $0.4417178$ & $0.441895$ & $0.5721592$ & $0.6556513$ \\
$031$ & bearing & turn & $16$ & 499--904 & $0.4683833$ & $0.4685792$ & $0.6057948$ & $0.6555829$ \\
$031$ & bearing & fresh & $16$ & 499--904 & $0.4417178$ & $0.441895$ & $0.5721592$ & $0.6556513$ \\
$032$ & bearing & mass & $32$ & 1878--3405 & $0.5002611$ & $0.5003991$ & $0.5721592$ & $0.6564631$ \\
\addlinespace[2.25pt]
$032$ & bearing & turn & $32$ & 1878--3405 & $0.5296795$ & $0.5298324$ & $0.6057948$ & $0.6564443$ \\
$032$ & bearing & fresh & $32$ & 1878--3405 & $0.5002611$ & $0.5003991$ & $0.5721592$ & $0.6564631$ \\
$033$ & bearing & mass & $64$ & 7288--13210 & $0.5343057$ & $0.5344188$ & $0.5721592$ & $0.6566983$ \\
$033$ & bearing & turn & $64$ & 7288--13210 & $0.5655978$ & $0.5657231$ & $0.6057948$ & $0.6566933$ \\
$033$ & bearing & fresh & $64$ & 7288--13210 & $0.5343057$ & $0.5344188$ & $0.5721592$ & $0.6566983$ \\
\addlinespace[2.25pt]
$034$ & C & mass & $8$ & 146--264 & $0.3649194$ & $0.3650643$ & $0.5481942$ & $0.6091139$ \\
$034$ & C & turn & $8$ & 146--264 & $0.3859068$ & $0.3860671$ & $0.5782176$ & $0.608914$ \\
$034$ & C & fresh & $8$ & 146--264 & $0.3649194$ & $0.3650643$ & $0.5481942$ & $0.6091139$ \\
$035$ & C & mass & $16$ & 520--943 & $0.44169$ & $0.4418254$ & $0.5481942$ & $0.6115419$ \\
$035$ & C & turn & $16$ & 520--943 & $0.4658111$ & $0.4659608$ & $0.5782176$ & $0.6114842$ \\
\addlinespace[2.25pt]
$035$ & C & fresh & $16$ & 520--943 & $0.44169$ & $0.4418254$ & $0.5481942$ & $0.6115419$ \\
$036$ & C & mass & $32$ & 1961--3554 & $0.4904141$ & $0.4905272$ & $0.5481942$ & $0.6123049$ \\
$036$ & C & turn & $32$ & 1961--3554 & $0.5169866$ & $0.5171115$ & $0.5782176$ & $0.612289$ \\
$036$ & C & fresh & $32$ & 1961--3554 & $0.4904141$ & $0.4905272$ & $0.5481942$ & $0.6123049$ \\
$037$ & C & mass & $64$ & 7607--13787 & $0.5180273$ & $0.5181266$ & $0.5481942$ & $0.6125208$ \\
\addlinespace[2.25pt]
$037$ & C & turn & $64$ & 7607--13787 & $0.5461705$ & $0.54628$ & $0.5782176$ & $0.6125166$ \\
$037$ & C & fresh & $64$ & 7607--13787 & $0.5180273$ & $0.5181266$ & $0.5481942$ & $0.6125208$ \\
$038$ & X & mass & $8$ & 143--260 & $0.3623276$ & $0.3624936$ & $0.5572658$ & $0.7206239$ \\
$038$ & X & turn & $8$ & 143--260 & $0.3842435$ & $0.384427$ & $0.5886294$ & $0.720377$ \\
$038$ & X & fresh & $8$ & 143--260 & $0.3623276$ & $0.3624936$ & $0.5572658$ & $0.7206239$ \\
\addlinespace[2.25pt]
$039$ & X & mass & $16$ & 512--928 & $0.4430252$ & $0.4431729$ & $0.5572658$ & $0.7234636$ \\
$039$ & X & turn & $16$ & 512--928 & $0.4681199$ & $0.4682833$ & $0.5886294$ & $0.7233926$ \\
$039$ & X & fresh & $16$ & 512--928 & $0.4430252$ & $0.4431729$ & $0.5572658$ & $0.7234636$ \\
$040$ & X & mass & $32$ & 1929--3496 & $0.4949796$ & $0.4951003$ & $0.5572658$ & $0.7243668$ \\
$040$ & X & turn & $32$ & 1929--3496 & $0.5226387$ & $0.5227723$ & $0.5886294$ & $0.7243472$ \\
\addlinespace[2.25pt]
$040$ & X & fresh & $32$ & 1929--3496 & $0.4949796$ & $0.4951003$ & $0.5572658$ & $0.7243668$ \\
$041$ & X & mass & $64$ & 7483--13563 & $0.5246615$ & $0.5247653$ & $0.5572658$ & $0.7246243$ \\
$041$ & X & turn & $64$ & 7483--13563 & $0.5539945$ & $0.5541091$ & $0.5886294$ & $0.7246191$ \\
$041$ & X & fresh & $64$ & 7483--13563 & $0.5246615$ & $0.5247653$ & $0.5572658$ & $0.7246243$ \\
\end{longtable}\endgroup
\Needspace{202pt}
\noindent Table~\ref{num:controls} compares changes in the timing, routing and availability of supply. The parameter $p$ denotes the probability of a swap in the swap rows and of a unit draw in the drift rows. In settings 054--065 the zero in this column denotes an unused parameter. The cut probability is zero for Intact and $.2$ for Cut, Early and Late. In the bearing experiments $p$ is the mean receipt probability under the original offer law (Section~\ref{d:S:loss}). Favourable and adverse timing put the larger receipt probability on steps with and without an offer, respectively. Uniform supply gives each step the same probability. The root ratio describes the long-time comparison at capacity $B$. In Intact 058 and 062 and Favourable 082 and 086 the ratio rounds to one but finite storage still permits loss. In Early the ratio is exactly one because replenishment precedes the otherwise unfunded withdrawal. Where available, the remaining columns give the measured log loss, its standard error, the finite-window prediction and the surplus exponent $\alpha$. Weighted estimates account for the difference between the sampling law and the law of interest.\par
\begingroup\fontsize{8.8}{11.2}\selectfont\setlength{\tabcolsep}{2pt}
\renewcommand{\arraystretch}{1.08}
\begin{longtable}{@{\extracolsep{\fill}}rlrrrrrrrr@{}}
\caption{Order of access and replacement.}\label{num:controls}\\
\toprule \datahead{Setting} & \datahead{Control} & \datahead{$B$} & \datahead{Age} & \datahead{$p$} & \datahead{Root ratio} & \datahead{Log loss} & \datahead{SE} & \datahead{Window} & \datahead{$\alpha$} \\\midrule\endfirsthead
\multicolumn{10}{@{}l}{\datahead{Table \thetable}\enspace Order of access and replacement\enspace\emph{(continued)}}\\[4pt]
\toprule \datahead{Setting} & \datahead{Control} & \datahead{$B$} & \datahead{Age} & \datahead{$p$} & \datahead{Root ratio} & \datahead{Log loss} & \datahead{SE} & \datahead{Window} & \datahead{$\alpha$} \\\midrule\endhead
\bottomrule\endfoot\bottomrule\endlastfoot
$042$ & Swap & $4$ & $8$ & $0$ & $0$ & -- & -- & -- & -- \\
$043$ & Swap & $4$ & $8$ & $0.5$ & $0.866025$ & -- & -- & -- & -- \\
$044$ & Swap & $4$ & $8$ & $1$ & $1$ & -- & -- & -- & -- \\
$045$ & Swap & $8$ & $23$ & $0$ & $0$ & -- & -- & -- & -- \\
$046$ & Swap & $8$ & $23$ & $0.5$ & $0.951057$ & -- & -- & -- & -- \\
\addlinespace[2.25pt]
$047$ & Swap & $8$ & $23$ & $1$ & $1$ & -- & -- & -- & -- \\
$048$ & Swap & $16$ & $75$ & $0$ & $0$ & -- & -- & -- & -- \\
$049$ & Swap & $16$ & $75$ & $0.5$ & $0.984808$ & -- & -- & -- & -- \\
$050$ & Swap & $16$ & $75$ & $1$ & $1$ & -- & -- & -- & -- \\
$051$ & Swap & $32$ & $266$ & $0$ & $0$ & -- & -- & -- & -- \\
\addlinespace[2.25pt]
$052$ & Swap & $32$ & $266$ & $0.5$ & $0.995734$ & -- & -- & -- & -- \\
$053$ & Swap & $32$ & $266$ & $1$ & $1$ & -- & -- & -- & -- \\
$054$ & Intact & $4$ & $80$ & $0$ & $0.999892$ & -- & -- & -- & -- \\
$055$ & Cut & $4$ & $80$ & $0$ & $0.982592$ & -- & -- & -- & -- \\
$056$ & Early & $4$ & $80$ & $0$ & $1$ & -- & -- & -- & -- \\
\addlinespace[2.25pt]
$057$ & Late & $4$ & $80$ & $0$ & $0.98474$ & -- & -- & -- & -- \\
$058$ & Intact & $8$ & $80$ & $0$ & $\approx 1$ & -- & -- & -- & -- \\
$059$ & Cut & $8$ & $80$ & $0$ & $0.982609$ & -- & -- & -- & -- \\
$060$ & Early & $8$ & $80$ & $0$ & $1$ & -- & -- & -- & -- \\
$061$ & Late & $8$ & $80$ & $0$ & $0.98474$ & -- & -- & -- & -- \\
\addlinespace[2.25pt]
$062$ & Intact & $16$ & $80$ & $0$ & $\approx 1$ & -- & -- & -- & -- \\
$063$ & Cut & $16$ & $80$ & $0$ & $0.982609$ & -- & -- & -- & -- \\
$064$ & Early & $16$ & $80$ & $0$ & $1$ & -- & -- & -- & -- \\
$065$ & Late & $16$ & $80$ & $0$ & $0.98474$ & -- & -- & -- & -- \\
$066$ & Drift & $4$ & $28$ & $0.65$ & $0.877583$ & -- & -- & -- & -- \\
\addlinespace[2.25pt]
$067$ & Drift & $8$ & $56$ & $0.65$ & $0.922598$ & -- & -- & -- & -- \\
$068$ & Drift & $16$ & $112$ & $0.65$ & $0.942788$ & -- & -- & -- & -- \\
$069$ & Drift & $32$ & $224$ & $0.65$ & $0.950442$ & -- & -- & -- & -- \\
$070$ & Drift & $3$ & $48$ & $0.3$ & $0.99105$ & $0.00895885$ & $8.354\mathord{\times}10^{-5}$ & $0.00899058$ & $0.847298$ \\
$071$ & Bearing & $3$ & $48$ & $0.8$ & $0.995931$ & $0.00408131$ & $4.155\mathord{\times}10^{-5}$ & $0.00407424$ & $0.834365$ \\
\addlinespace[2.25pt]
$072$ & Drift & $6$ & $400$ & $0.3$ & $0.999381$ & $0.000610381$ & $7.464\mathord{\times}10^{-6}$ & $0.00061906$ & $0.847298$ \\
$073$ & Bearing & $6$ & $400$ & $0.8$ & $0.999713$ & $0.00028221$ & $3.547\mathord{\times}10^{-6}$ & $0.000287522$ & $0.834365$ \\
$074$ & Drift & $9$ & $4800$ & $0.3$ & $0.999952$ & $4.78288\mathord{\times}10^{-5}$ & $7.171\mathord{\times}10^{-7}$ & $4.7888\mathord{\times}10^{-5}$ & $0.847298$ \\
$075$ & Bearing & $9$ & $4800$ & $0.8$ & $0.999977$ & $2.30337\mathord{\times}10^{-5}$ & $3.226\mathord{\times}10^{-7}$ & $2.307\mathord{\times}10^{-5}$ & $0.834365$ \\
$076$ & Drift & $12$ & $56000$ & $0.3$ & $0.999996$ & $3.74128\mathord{\times}10^{-6}$ & $5.125\mathord{\times}10^{-8}$ & $3.76205\mathord{\times}10^{-6}$ & $0.847298$ \\
\addlinespace[2.25pt]
$077$ & Bearing & $12$ & $56000$ & $0.8$ & $0.999998$ & $1.83018\mathord{\times}10^{-6}$ & $2.428\mathord{\times}10^{-8}$ & $1.88344\mathord{\times}10^{-6}$ & $0.834365$ \\
$078$ & Favourable & $2$ & $48$ & $0.6$ & $0.999371$ & -- & -- & -- & -- \\
$079$ & Adverse & $2$ & $48$ & $0.6$ & $0.919946$ & -- & -- & -- & -- \\
$080$ & Uniform & $2$ & $48$ & $0.6$ & $0.957538$ & -- & -- & -- & -- \\
$081$ & Purge & $2$ & $48$ & $0.8$ & $0.950285$ & -- & -- & -- & -- \\
\addlinespace[2.25pt]
$082$ & Favourable & $6$ & $48$ & $0.6$ & $\approx 1$ & -- & -- & -- & -- \\
$083$ & Adverse & $6$ & $48$ & $0.6$ & $0.965171$ & -- & -- & -- & -- \\
$084$ & Uniform & $6$ & $48$ & $0.6$ & $0.986844$ & -- & -- & -- & -- \\
$085$ & Purge & $6$ & $48$ & $0.8$ & $0.95382$ & -- & -- & -- & -- \\
$086$ & Favourable & $12$ & $48$ & $0.6$ & $\approx 1$ & -- & -- & -- & -- \\
\addlinespace[2.25pt]
$087$ & Adverse & $12$ & $48$ & $0.6$ & $0.97874$ & -- & -- & -- & -- \\
$088$ & Uniform & $12$ & $48$ & $0.6$ & $0.99401$ & -- & -- & -- & -- \\
$089$ & Purge & $12$ & $48$ & $0.8$ & $0.953827$ & -- & -- & -- & -- \\
\end{longtable}\endgroup
\Needspace{320pt}
\noindent In Table~\ref{num:extrap}, the estimated coefficient at capacity 64 receives weight two and the estimate at 32 receives weight $-1$. The finite fit applies the same weights to the finite predictions over the two observation windows. This separates sampling error from the effect of extrapolation. The last three columns are deterministic matrix calculations at the capacities indicated, with no additional sampling.\par
\begingroup\fontsize{9.2}{11.7}\selectfont\setlength{\tabcolsep}{2.25pt}
\renewcommand{\arraystretch}{1.08}
\begin{longtable}{@{\extracolsep{\fill}}llrrrrrrr@{}}
\caption{Extrapolation across capacities.}\label{num:extrap}\\
\toprule \datahead{Arm} & \datahead{Mark} & \datahead{Estimate} & \datahead{SE} & \datahead{Finite fit} & \datahead{Limit} & \datahead{128} & \datahead{256} & \datahead{512} \\\midrule\endfirsthead
\multicolumn{9}{@{}l}{\datahead{Table \thetable}\enspace Extrapolation across capacities\enspace\emph{(continued)}}\\[4pt]
\toprule \datahead{Arm} & \datahead{Mark} & \datahead{Estimate} & \datahead{SE} & \datahead{Finite fit} & \datahead{Limit} & \datahead{128} & \datahead{256} & \datahead{512} \\\midrule\endhead
\bottomrule\endfoot\bottomrule\endlastfoot
$0.0$ & turn & $1.23423$ & $0.011379$ & $1.2296$ & $1.2337$ & $1.20532$ & $1.21938$ & $1.22651$ \\
$0.35$ & turn & $1.29608$ & $0.0120609$ & $1.29548$ & $1.29983$ & $1.26993$ & $1.28474$ & $1.29225$ \\
$0.6$ & turn & $1.44987$ & $0.0164101$ & $1.46056$ & $1.46551$ & $1.4318$ & $1.4485$ & $1.45697$ \\
$0.8$ & turn & $1.784$ & $0.0260688$ & $1.77813$ & $1.78416$ & $1.74312$ & $1.76345$ & $1.77376$ \\
$0.95$ & turn & $2.5281$ & $0.0620281$ & $2.52129$ & $2.5292$ & $2.47094$ & $2.49981$ & $2.51444$ \\
\addlinespace[2.25pt]
$1.0$ & turn & $4.856$ & $0.0600458$ & $4.90647$ & $4.9348$ & $4.7846$ & $4.85871$ & $4.8965$ \\
bearing & turn & $0.61468$ & $0.00733848$ & $0.601516$ & $0.605795$ & $0.585202$ & $0.595354$ & $0.600538$ \\
bearing & fresh & $0.579486$ & $0.00616377$ & $0.56835$ & $0.572159$ & $0.552797$ & $0.562351$ & $0.567223$ \\
C & turn & $0.572409$ & $0.00666414$ & $0.575354$ & $0.578218$ & $0.561884$ & $0.569957$ & $0.574063$ \\
C & fresh & $0.538391$ & $0.00554$ & $0.54564$ & $0.548194$ & $0.532837$ & $0.540433$ & $0.544292$ \\
\addlinespace[2.25pt]
X & turn & $0.579745$ & $0.00724515$ & $0.58535$ & $0.588629$ & $0.570948$ & $0.57968$ & $0.584127$ \\
X & fresh & $0.551971$ & $0.00694211$ & $0.554343$ & $0.557266$ & $0.540643$ & $0.548859$ & $0.553038$ \\
\end{longtable}\endgroup
\Needspace{320pt}
\noindent Table~\ref{num:power} distinguishes two effects of increasing capacity. The improvement indicator is one when the estimate of the scaled coefficient at $64$ is closer to its limit than the estimate at $8$. The loss ratio compares losses \emph{per period} at $32$ and $64$. Its base-two logarithm is the effective power. All ratios exceed one, but none reaches the asymptotic ratio of four. Standard errors describe sampling variability at these sizes.\par
\begingroup\fontsize{9.2}{11.7}\selectfont\setlength{\tabcolsep}{2.25pt}
\renewcommand{\arraystretch}{1.08}
\begin{longtable}{@{\extracolsep{\fill}}llrrrrr@{}}
\caption{Change of scale from 32 to 64.}\label{num:power}\\
\toprule \datahead{Arm} & \datahead{Mark} & \datahead{Improved} & \datahead{Power} & \datahead{SE} & \datahead{Loss ratio} & \datahead{Ratio SE} \\\midrule\endfirsthead
\multicolumn{7}{@{}l}{\datahead{Table \thetable}\enspace Change of scale from 32 to 64\enspace\emph{(continued)}}\\[4pt]
\toprule \datahead{Arm} & \datahead{Mark} & \datahead{Improved} & \datahead{Power} & \datahead{SE} & \datahead{Loss ratio} & \datahead{Ratio SE} \\\midrule\endhead
\bottomrule\endfoot\bottomrule\endlastfoot
$0.0$ & turn & $1$ & $1.93164$ & $0.00868069$ & $3.81489$ & $0.0229542$ \\
$0.35$ & turn & $1$ & $1.93726$ & $0.00902835$ & $3.82977$ & $0.0239666$ \\
$0.6$ & turn & $1$ & $1.94177$ & $0.0107679$ & $3.84178$ & $0.0286741$ \\
$0.8$ & turn & $1$ & $1.93503$ & $0.0143551$ & $3.82387$ & $0.0380482$ \\
$0.95$ & turn & $1$ & $1.9414$ & $0.0236907$ & $3.84078$ & $0.0630698$ \\
\addlinespace[2.25pt]
$1.0$ & turn & $1$ & $1.9266$ & $0.0122828$ & $3.80159$ & $0.0323658$ \\
bearing & turn & $1$ & $1.88115$ & $0.0116536$ & $3.68368$ & $0.0297556$ \\
bearing & fresh & $1$ & $1.87957$ & $0.0102328$ & $3.67965$ & $0.0260991$ \\
C & turn & $1$ & $1.91903$ & $0.010971$ & $3.78168$ & $0.0287578$ \\
C & fresh & $1$ & $1.92485$ & $0.0101125$ & $3.79697$ & $0.0266146$ \\
\addlinespace[2.25pt]
X & turn & $1$ & $1.92994$ & $0.0120886$ & $3.8104$ & $0.0319279$ \\
X & fresh & $1$ & $1.92668$ & $0.0118286$ & $3.8018$ & $0.0311709$ \\
\end{longtable}\endgroup
\FloatBarrier\Needspace{14\baselineskip}
\section{Long histories, entry and occupation}\label{num:histories}
\noindent Table~\ref{num:long} follows each sample through formation, entry and service. It then imposes a window or a lower threshold on the number of changes ($a$) or changes with a fresh receipt ($b$). These seven events share the same simulated histories. The two ages at each capacity also share the same formation sample. The counts headed Formed and Ready refer to the sampling law. The weights recover formation and entry probabilities under the original law. For service and the four count events, we give the joint probability of entry and the indicated outcome divided by $R^n$, where $n$ denotes age and $R$ the unrestricted service factor.\par
\begingroup\fontsize{9.2}{11.7}\selectfont\setlength{\tabcolsep}{2.25pt}
\renewcommand{\arraystretch}{1.08}
\begin{longtable}{@{\extracolsep{\fill}}rrlrrrrrr@{}}
\caption{Entry and long histories.}\label{num:long}\\
\toprule \datahead{$B$} & \datahead{Age} & \datahead{Event} & \datahead{$N$} & \datahead{Formed} & \datahead{Ready} & \datahead{Estimate} & \datahead{Finite} & \datahead{Relative SE} \\\midrule\endfirsthead
\multicolumn{9}{@{}l}{\datahead{Table \thetable}\enspace Entry and long histories\enspace\emph{(continued)}}\\[4pt]
\toprule \datahead{$B$} & \datahead{Age} & \datahead{Event} & \datahead{$N$} & \datahead{Formed} & \datahead{Ready} & \datahead{Estimate} & \datahead{Finite} & \datahead{Relative SE} \\\midrule\endhead
\bottomrule\endfoot\bottomrule\endlastfoot
$4$ & $1024$ & Formation & $262144$ & $98808$ & $41967$ & $0.000756662$ & $0.000757796$ & $0.002145$ \\
$4$ & $1024$ & Entry & $262144$ & $98808$ & $41967$ & $0.000321379$ & $0.000321588$ & $0.004206$ \\
$4$ & $1024$ & Service & $262144$ & $98808$ & $41967$ & $5.51072\mathord{\times}10^{-11}$ & $5.5404\mathord{\times}10^{-11}$ & $0.004127$ \\
$4$ & $1024$ & Window $a$ & $262144$ & $98808$ & $41967$ & $1.70302\mathord{\times}10^{-11}$ & $1.70354\mathord{\times}10^{-11}$ & $0.008328$ \\
$4$ & $1024$ & Window $b$ & $262144$ & $98808$ & $41967$ & $4.27466\mathord{\times}10^{-11}$ & $4.29827\mathord{\times}10^{-11}$ & $0.005008$ \\
\addlinespace[2.25pt]
$4$ & $1024$ & Threshold $a$ & $262144$ & $98808$ & $41967$ & $2.76402\mathord{\times}10^{-12}$ & $2.82788\mathord{\times}10^{-12}$ & $0.02246$ \\
$4$ & $1024$ & Threshold $b$ & $262144$ & $98808$ & $41967$ & $2.34045\mathord{\times}10^{-11}$ & $2.37102\mathord{\times}10^{-11}$ & $0.006725$ \\
$4$ & $2048$ & Formation & $262144$ & $98808$ & $41967$ & $3.78393\mathord{\times}10^{-8}$ & $3.7896\mathord{\times}10^{-8}$ & $0.002145$ \\
$4$ & $2048$ & Entry & $262144$ & $98808$ & $41967$ & $1.60716\mathord{\times}10^{-8}$ & $1.6082\mathord{\times}10^{-8}$ & $0.004206$ \\
$4$ & $2048$ & Service & $262144$ & $98808$ & $41967$ & $3.99873\mathord{\times}10^{-22}$ & $4.00883\mathord{\times}10^{-22}$ & $0.004682$ \\
\addlinespace[2.25pt]
$4$ & $2048$ & Window $a$ & $262144$ & $98808$ & $41967$ & $5.13222\mathord{\times}10^{-23}$ & $5.08969\mathord{\times}10^{-23}$ & $0.01312$ \\
$4$ & $2048$ & Window $b$ & $262144$ & $98808$ & $41967$ & $3.09492\mathord{\times}10^{-22}$ & $3.09867\mathord{\times}10^{-22}$ & $0.005762$ \\
$4$ & $2048$ & Threshold $a$ & $262144$ & $98808$ & $41967$ & $3.98217\mathord{\times}10^{-24}$ & $4.32792\mathord{\times}10^{-24}$ & $0.05074$ \\
$4$ & $2048$ & Threshold $b$ & $262144$ & $98808$ & $41967$ & $1.55802\mathord{\times}10^{-22}$ & $1.56132\mathord{\times}10^{-22}$ & $0.007742$ \\
$8$ & $4096$ & Formation & $262144$ & $99260$ & $42102$ & $0.000760124$ & $0.000757796$ & $0.002398$ \\
\addlinespace[2.25pt]
$8$ & $4096$ & Entry & $262144$ & $99260$ & $42102$ & $0.000322413$ & $0.000320945$ & $0.004208$ \\
$8$ & $4096$ & Service & $262144$ & $99260$ & $42102$ & $5.8638\mathord{\times}10^{-14}$ & $5.81802\mathord{\times}10^{-14}$ & $0.00442$ \\
$8$ & $4096$ & Window $a$ & $262144$ & $99260$ & $42102$ & $1.63924\mathord{\times}10^{-14}$ & $1.62502\mathord{\times}10^{-14}$ & $0.007386$ \\
$8$ & $4096$ & Window $b$ & $262144$ & $99260$ & $42102$ & $4.59996\mathord{\times}10^{-14}$ & $4.57323\mathord{\times}10^{-14}$ & $0.005829$ \\
$8$ & $4096$ & Threshold $a$ & $262144$ & $99260$ & $42102$ & $2.60275\mathord{\times}10^{-15}$ & $2.5411\mathord{\times}10^{-15}$ & $0.02397$ \\
\addlinespace[2.25pt]
$8$ & $4096$ & Threshold $b$ & $262144$ & $99260$ & $42102$ & $2.89477\mathord{\times}10^{-14}$ & $2.86649\mathord{\times}10^{-14}$ & $0.006113$ \\
$8$ & $8192$ & Formation & $262144$ & $99260$ & $42102$ & $3.80124\mathord{\times}10^{-8}$ & $3.7896\mathord{\times}10^{-8}$ & $0.002398$ \\
$8$ & $8192$ & Entry & $262144$ & $99260$ & $42102$ & $1.61233\mathord{\times}10^{-8}$ & $1.60499\mathord{\times}10^{-8}$ & $0.004208$ \\
$8$ & $8192$ & Service & $262144$ & $99260$ & $42102$ & $4.28882\mathord{\times}10^{-28}$ & $4.26988\mathord{\times}10^{-28}$ & $0.004802$ \\
$8$ & $8192$ & Window $a$ & $262144$ & $99260$ & $42102$ & $4.05206\mathord{\times}10^{-29}$ & $4.00991\mathord{\times}10^{-29}$ & $0.01766$ \\
\addlinespace[2.25pt]
$8$ & $8192$ & Window $b$ & $262144$ & $99260$ & $42102$ & $3.37521\mathord{\times}10^{-28}$ & $3.36449\mathord{\times}10^{-28}$ & $0.006025$ \\
$8$ & $8192$ & Threshold $a$ & $262144$ & $99260$ & $42102$ & $2.99109\mathord{\times}10^{-30}$ & $3.12977\mathord{\times}10^{-30}$ & $0.0607$ \\
$8$ & $8192$ & Threshold $b$ & $262144$ & $99260$ & $42102$ & $2.0717\mathord{\times}10^{-28}$ & $2.07087\mathord{\times}10^{-28}$ & $0.006851$ \\
$16$ & $16384$ & Formation & $262144$ & $99048$ & $41982$ & $0.0007585$ & $0.000757796$ & $0.002449$ \\
$16$ & $16384$ & Entry & $262144$ & $99048$ & $41982$ & $0.000321494$ & $0.000319664$ & $0.004345$ \\
\addlinespace[2.25pt]
$16$ & $16384$ & Service & $262144$ & $99048$ & $41982$ & $2.11456\mathord{\times}10^{-16}$ & $2.10126\mathord{\times}10^{-16}$ & $0.004689$ \\
$16$ & $16384$ & Window $a$ & $262144$ & $99048$ & $41982$ & $5.0249\mathord{\times}10^{-17}$ & $4.96252\mathord{\times}10^{-17}$ & $0.009862$ \\
$16$ & $16384$ & Window $b$ & $262144$ & $99048$ & $41982$ & $1.6576\mathord{\times}10^{-16}$ & $1.65397\mathord{\times}10^{-16}$ & $0.005116$ \\
$16$ & $16384$ & Threshold $a$ & $262144$ & $99048$ & $41982$ & $7.01044\mathord{\times}10^{-18}$ & $6.91092\mathord{\times}10^{-18}$ & $0.02841$ \\
$16$ & $16384$ & Threshold $b$ & $262144$ & $99048$ & $41982$ & $1.10304\mathord{\times}10^{-16}$ & $1.08086\mathord{\times}10^{-16}$ & $0.007561$ \\
\addlinespace[2.25pt]
$16$ & $32768$ & Formation & $262144$ & $99048$ & $41982$ & $3.79312\mathord{\times}10^{-8}$ & $3.7896\mathord{\times}10^{-8}$ & $0.002449$ \\
$16$ & $32768$ & Entry & $262144$ & $99048$ & $41982$ & $1.60773\mathord{\times}10^{-8}$ & $1.59858\mathord{\times}10^{-8}$ & $0.004345$ \\
$16$ & $32768$ & Service & $262144$ & $99048$ & $41982$ & $5.52735\mathord{\times}10^{-33}$ & $5.48424\mathord{\times}10^{-33}$ & $0.004522$ \\
$16$ & $32768$ & Window $a$ & $262144$ & $99048$ & $41982$ & $3.80622\mathord{\times}10^{-34}$ & $3.84703\mathord{\times}10^{-34}$ & $0.0165$ \\
$16$ & $32768$ & Window $b$ & $262144$ & $99048$ & $41982$ & $4.32898\mathord{\times}10^{-33}$ & $4.31474\mathord{\times}10^{-33}$ & $0.005467$ \\
\addlinespace[2.25pt]
$16$ & $32768$ & Threshold $a$ & $262144$ & $99048$ & $41982$ & $2.71767\mathord{\times}10^{-35}$ & $2.51019\mathord{\times}10^{-35}$ & $0.06396$ \\
$16$ & $32768$ & Threshold $b$ & $262144$ & $99048$ & $41982$ & $2.87712\mathord{\times}10^{-33}$ & $2.84128\mathord{\times}10^{-33}$ & $0.006699$ \\
$32$ & $65536$ & Formation & $262144$ & $98722$ & $41167$ & $0.000756004$ & $0.000757796$ & $0.002653$ \\
$32$ & $65536$ & Entry & $262144$ & $98722$ & $41167$ & $0.000315253$ & $0.000317116$ & $0.003766$ \\
$32$ & $65536$ & Service & $262144$ & $98722$ & $41167$ & $4.9249\mathord{\times}10^{-18}$ & $4.96791\mathord{\times}10^{-18}$ & $0.004678$ \\
\addlinespace[2.25pt]
$32$ & $65536$ & Window $a$ & $262144$ & $98722$ & $41167$ & $1.03398\mathord{\times}10^{-18}$ & $1.04263\mathord{\times}10^{-18}$ & $0.01236$ \\
$32$ & $65536$ & Window $b$ & $262144$ & $98722$ & $41167$ & $3.87844\mathord{\times}10^{-18}$ & $3.91196\mathord{\times}10^{-18}$ & $0.00506$ \\
$32$ & $65536$ & Threshold $a$ & $262144$ & $98722$ & $41167$ & $1.34184\mathord{\times}10^{-19}$ & $1.34282\mathord{\times}10^{-19}$ & $0.0311$ \\
$32$ & $65536$ & Threshold $b$ & $262144$ & $98722$ & $41167$ & $2.54509\mathord{\times}10^{-18}$ & $2.56323\mathord{\times}10^{-18}$ & $0.007236$ \\
$32$ & $131072$ & Formation & $262144$ & $98722$ & $41167$ & $3.78064\mathord{\times}10^{-8}$ & $3.7896\mathord{\times}10^{-8}$ & $0.002653$ \\
\addlinespace[2.25pt]
$32$ & $131072$ & Entry & $262144$ & $98722$ & $41167$ & $1.57652\mathord{\times}10^{-8}$ & $1.58584\mathord{\times}10^{-8}$ & $0.003766$ \\
$32$ & $131072$ & Service & $262144$ & $98722$ & $41167$ & $3.03963\mathord{\times}10^{-36}$ & $3.06689\mathord{\times}10^{-36}$ & $0.004699$ \\
$32$ & $131072$ & Window $a$ & $262144$ & $98722$ & $41167$ & $1.58783\mathord{\times}10^{-37}$ & $1.6313\mathord{\times}10^{-37}$ & $0.02296$ \\
$32$ & $131072$ & Window $b$ & $262144$ & $98722$ & $41167$ & $2.37647\mathord{\times}10^{-36}$ & $2.41395\mathord{\times}10^{-36}$ & $0.005503$ \\
$32$ & $131072$ & Threshold $a$ & $262144$ & $98722$ & $41167$ & $8.01526\mathord{\times}10^{-39}$ & $9.48951\mathord{\times}10^{-39}$ & $0.1057$ \\
\addlinespace[2.25pt]
$32$ & $131072$ & Threshold $b$ & $262144$ & $98722$ & $41167$ & $1.57205\mathord{\times}10^{-36}$ & $1.59923\mathord{\times}10^{-36}$ & $0.006944$ \\
\end{longtable}\endgroup
\Needspace{202pt}
\noindent Table~\ref{num:prices} uses the two ages in Table~\ref{num:long} to compute each slope. We take the ratio of the earlier to the later mass, using the normalisation in that table, and divide its natural logarithm by $64$. The finite calculation uses the same ages. The leading term comes from the limiting law. The difference between these predictions is independent of sampling error. At a given capacity, both formation masses multiply the same positive count by deterministic weights, as do both entry masses. The paired sampling errors of these two slopes therefore vanish identically.\par
\begingroup\fontsize{9.2}{11.7}\selectfont\setlength{\tabcolsep}{2.25pt}
\renewcommand{\arraystretch}{1.08}
\begin{longtable}{@{\extracolsep{\fill}}rlrrrr@{}}
\caption{Long-history slopes.}\label{num:prices}\\
\toprule \datahead{$B$} & \datahead{Event} & \datahead{Estimate} & \datahead{Finite} & \datahead{SE} & \datahead{Leading} \\\midrule\endfirsthead
\multicolumn{6}{@{}l}{\datahead{Table \thetable}\enspace Long-history slopes\enspace\emph{(continued)}}\\[4pt]
\toprule \datahead{$B$} & \datahead{Event} & \datahead{Estimate} & \datahead{Finite} & \datahead{SE} & \datahead{Leading} \\\midrule\endhead
\bottomrule\endfoot\bottomrule\endlastfoot
$4$ & Formation & $0.1547394$ & $0.1547394$ & $0$ & $0.16$ \\
$4$ & Entry & $0.1547394$ & $0.1547394$ & $0$ & $0.16$ \\
$4$ & Service & $0.4007681$ & $0.4008125$ & $2.682289\mathord{\times}10^{-5}$ & $0.7321592$ \\
$4$ & Window $a$ & $0.4144983$ & $0.414633$ & $0.0001922555$ & $0.7657948$ \\
$4$ & Window $b$ & $0.4008028$ & $0.4008699$ & $5.848135\mathord{\times}10^{-5}$ & $0.7321592$ \\
\addlinespace[2.25pt]
$4$ & Threshold $a$ & $0.4260294$ & $0.4250853$ & $0.0007412351$ & $0.7657948$ \\
$4$ & Threshold $b$ & $0.4021151$ & $0.4022848$ & $9.099555\mathord{\times}10^{-5}$ & $0.7321592$ \\
$8$ & Formation & $0.1547394$ & $0.1547394$ & $0$ & $0.16$ \\
$8$ & Entry & $0.1547394$ & $0.1547394$ & $0$ & $0.16$ \\
$8$ & Service & $0.5085778$ & $0.5085245$ & $3.792083\mathord{\times}10^{-5}$ & $0.7321592$ \\
\addlinespace[2.25pt]
$8$ & Window $a$ & $0.5255279$ & $0.5255552$ & $0.0002569698$ & $0.7657948$ \\
$8$ & Window $b$ & $0.5085278$ & $0.5084865$ & $5.793141\mathord{\times}10^{-5}$ & $0.7321592$ \\
$8$ & Threshold $a$ & $0.5374954$ & $0.5364127$ & $0.0009001919$ & $0.7657948$ \\
$8$ & Threshold $b$ & $0.5089176$ & $0.5087705$ & $8.420486\mathord{\times}10^{-5}$ & $0.7321592$ \\
$16$ & Formation & $0.1547394$ & $0.1547394$ & $0$ & $0.16$ \\
\addlinespace[2.25pt]
$16$ & Entry & $0.1547394$ & $0.1547394$ & $0$ & $0.16$ \\
$16$ & Service & $0.5966107$ & $0.5966344$ & $3.715506\mathord{\times}10^{-5}$ & $0.7321592$ \\
$16$ & Window $a$ & $0.6159643$ & $0.6156025$ & $0.0002542962$ & $0.7657948$ \\
$16$ & Window $b$ & $0.5966248$ & $0.596642$ & $6.209521\mathord{\times}10^{-5}$ & $0.7321592$ \\
$16$ & Threshold $a$ & $0.6264308$ & $0.6274483$ & $0.00103609$ & $0.7657948$ \\
\addlinespace[2.25pt]
$16$ & Threshold $b$ & $0.5966441$ & $0.5965226$ & $8.004941\mathord{\times}10^{-5}$ & $0.7321592$ \\
$32$ & Formation & $0.1547394$ & $0.1547394$ & $0$ & $0.16$ \\
$32$ & Entry & $0.1547394$ & $0.1547394$ & $0$ & $0.16$ \\
$32$ & Service & $0.6551422$ & $0.6551385$ & $5.12485\mathord{\times}10^{-5}$ & $0.7321592$ \\
$32$ & Window $a$ & $0.6768776$ & $0.6765857$ & $0.0003555894$ & $0.7657948$ \\
\addlinespace[2.25pt]
$32$ & Window $b$ & $0.6552554$ & $0.6551454$ & $7.087136\mathord{\times}10^{-5}$ & $0.7321592$ \\
$32$ & Threshold $a$ & $0.6916312$ & $0.6890045$ & $0.001679405$ & $0.7657948$ \\
$32$ & Threshold $b$ & $0.65513$ & $0.654973$ & $0.0001102287$ & $0.7321592$ \\
\end{longtable}\endgroup
\Needspace{320pt}
\noindent Table~\ref{num:joint} shows how the cost of entry affects survival when a minimum number of changes is required. Both the conditional and the joint columns report the probability of surviving and meeting the threshold divided by $R^n$, where $R=.656784$ and $n$ is the age. The two marks $a$ and $b$ use the same 524,288 assignments at each setting. Only ready starts enter the conditional estimate. The joint estimate retains failures at entry and uses the original probability weights. Its standard error appears alongside it.\par
\begingroup\fontsize{8.5}{10.8}\selectfont\setlength{\tabcolsep}{1.9pt}
\renewcommand{\arraystretch}{1.08}
\begin{longtable}{@{\extracolsep{\fill}}rrrlrrrrrrr@{}}
\caption{Conditional and joint events.}\label{num:joint}\\
\toprule \datahead{Setting} & \datahead{$B$} & \datahead{Age} & \datahead{Mark} & \datahead{Formed} & \datahead{Ready} & \datahead{Cond.} & \datahead{Finite cond.} & \datahead{Joint} & \datahead{SE} & \datahead{Finite joint} \\\midrule\endfirsthead
\multicolumn{11}{@{}l}{\datahead{Table \thetable}\enspace Conditional and joint events\enspace\emph{(continued)}}\\[4pt]
\toprule \datahead{Setting} & \datahead{$B$} & \datahead{Age} & \datahead{Mark} & \datahead{Formed} & \datahead{Ready} & \datahead{Cond.} & \datahead{Finite cond.} & \datahead{Joint} & \datahead{SE} & \datahead{Finite joint} \\\midrule\endhead
\bottomrule\endfoot\bottomrule\endlastfoot
$090$ & $4$ & $21$ & $a$ & $313402$ & $133044$ & $0.40435$ & $0.40407$ & $0.10261$ & $0.00037687$ & $0.10251$ \\
$090$ & $4$ & $21$ & $b$ & $313402$ & $133044$ & $0.35606$ & $0.35526$ & $0.090355$ & $0.00036478$ & $0.090124$ \\
$091$ & $4$ & $52$ & $a$ & $287121$ & $121907$ & $0.20244$ & $0.20166$ & $0.047072$ & $0.00027005$ & $0.046965$ \\
$091$ & $4$ & $52$ & $b$ & $287121$ & $121907$ & $0.2512$ & $0.24983$ & $0.058409$ & $0.00028861$ & $0.058185$ \\
$092$ & $8$ & $83$ & $a$ & $313831$ & $132720$ & $0.32744$ & $0.32606$ & $0.08289$ & $0.00035493$ & $0.082607$ \\
\addlinespace[2.25pt]
$092$ & $8$ & $83$ & $b$ & $313831$ & $132720$ & $0.39821$ & $0.39526$ & $0.10081$ & $0.0004028$ & $0.10014$ \\
$093$ & $8$ & $207$ & $a$ & $288154$ & $121832$ & $0.1475$ & $0.14747$ & $0.034276$ & $0.00022791$ & $0.034301$ \\
$093$ & $8$ & $207$ & $b$ & $288154$ & $121832$ & $0.19627$ & $0.19594$ & $0.045608$ & $0.00025308$ & $0.045575$ \\
$094$ & $16$ & $331$ & $a$ & $314125$ & $132743$ & $0.31897$ & $0.31869$ & $0.08076$ & $0.00035113$ & $0.08043$ \\
$094$ & $16$ & $331$ & $b$ & $314125$ & $132743$ & $0.35235$ & $0.35252$ & $0.08921$ & $0.00038228$ & $0.088967$ \\
\addlinespace[2.25pt]
$095$ & $16$ & $828$ & $a$ & $287422$ & $121263$ & $0.10536$ & $0.10634$ & $0.024368$ & $0.0001918$ & $0.024636$ \\
$095$ & $16$ & $828$ & $b$ & $287422$ & $121263$ & $0.14887$ & $0.14928$ & $0.034433$ & $0.000227$ & $0.034583$ \\
\end{longtable}\endgroup
\Needspace{285pt}
\noindent Table~\ref{num:mix} shows how the distribution of capacity changes among survivors. The mode and the fraction within 25\% of the predicted size use the finite law. The observed count is unweighted. The standard error applies to the weighted survival probability. The last four columns compare the measured log cost and the implied log odds with their leading approximations. The odds use the illustrative per-period log advantage $.009$ before subtracting the entry disadvantage $T_0$. They are calculated from the measured masses without simulating a rival.\par
\begingroup\fontsize{8.6}{10.9}\selectfont\setlength{\tabcolsep}{1.8pt}
\renewcommand{\arraystretch}{1.08}
\begin{longtable}{@{\extracolsep{\fill}}lrrrrrrrrr@{}}
\caption{Selection of size and occupation.}\label{num:mix}\\
\toprule \datahead{Supply} & \datahead{Age} & \datahead{Mode} & \datahead{25\% band} & \datahead{Raw} & \datahead{Mass SE} & \datahead{Cost} & \datahead{Leading} & \datahead{Cross.} & \datahead{Lead. cross.} \\\midrule\endfirsthead
\multicolumn{10}{@{}l}{\datahead{Table \thetable}\enspace Selection of size and occupation\enspace\emph{(continued)}}\\[4pt]
\toprule \datahead{Supply} & \datahead{Age} & \datahead{Mode} & \datahead{25\% band} & \datahead{Raw} & \datahead{Mass SE} & \datahead{Cost} & \datahead{Leading} & \datahead{Cross.} & \datahead{Lead. cross.} \\\midrule\endhead
\bottomrule\endfoot\bottomrule\endlastfoot
critical & $128$ & $15$ & $0.30216$ & $314928$ & $0.00095602$ & $1.1965$ & $1.735$ & $-0.044507$ & $-0.58303$ \\
critical & $1024$ & $32$ & $0.45706$ & $233488$ & $0.00033268$ & $2.6243$ & $3.4701$ & $6.5917$ & $5.7459$ \\
critical & $8192$ & $65$ & $0.6128$ & $107386$ & $2.5524\mathord{\times}10^{-5}$ & $5.7974$ & $6.9401$ & $67.931$ & $66.788$ \\
critical & $65536$ & $131$ & $0.78715$ & $16449$ & $1.7799\mathord{\times}10^{-7}$ & $12.425$ & $13.88$ & $577.4$ & $575.94$ \\
surplus & $128$ & $5$ & $0.18029$ & $143492$ & $0.00036576$ & $3.192$ & $5.4512$ & $-2.04$ & $-4.2992$ \\
\addlinespace[2.25pt]
surplus & $1024$ & $8$ & $0.25446$ & $122067$ & $6.2543\mathord{\times}10^{-5}$ & $5.2118$ & $7.7874$ & $4.0042$ & $1.4286$ \\
surplus & $8192$ & $12$ & $0.41301$ & $102725$ & $8.0794\mathord{\times}10^{-6}$ & $7.4729$ & $10.124$ & $66.255$ & $63.604$ \\
surplus & $65536$ & $17$ & $0.63757$ & $86111$ & $6.3076\mathord{\times}10^{-7}$ & $9.8205$ & $12.46$ & $580$ & $577.36$ \\
\end{longtable}\endgroup
\Needspace{200pt}
\section{Commissioning costs and pooled frequencies}\label{num:pooled}
\noindent Table~\ref{num:commission} separates the work common to both programs from the additional cost of each (M and P). The sign gives the initial orientation of the catalytic wall (C) or exchange pair (X). Each calibration under the retained schedule supplies the starting state for 6,144 assignments in the four-demand test. The components are summed before rounding. A device assembled from blank material would also need the initial inventory.\par
\begingroup\fontsize{9}{11.4}\selectfont\setlength{\tabcolsep}{2pt}
\renewcommand{\arraystretch}{1.08}
\begin{longtable}{@{\extracolsep{\fill}}lrrrr@{}}
\caption{Expenditure before the first period, in work packets.}\label{num:commission}\\
\toprule \datahead{Entry} & \datahead{Shared} & \datahead{M} & \datahead{P} & \datahead{Total} \\\midrule\endfirsthead
\multicolumn{5}{@{}l}{\datahead{Table \thetable}\enspace Expenditure before the first period, in work packets\enspace\emph{(continued)}}\\[4pt]
\toprule \datahead{Entry} & \datahead{Shared} & \datahead{M} & \datahead{P} & \datahead{Total} \\\midrule\endhead
\bottomrule\endfoot\bottomrule\endlastfoot
$\mathrm{C}_{+}$ & $3.9215679\mathord{\times}10^{614}$ & $4.6313238\mathord{\times}10^{576}$ & $3.9366253\mathord{\times}10^{576}$ & $3.9215679\mathord{\times}10^{614}$ \\
$\mathrm{C}_{-}$ & $3.9215679\mathord{\times}10^{614}$ & $4.6313238\mathord{\times}10^{576}$ & $3.9366253\mathord{\times}10^{576}$ & $3.9215679\mathord{\times}10^{614}$ \\
$\mathrm{X}_{+}$ & $2.3598929\mathord{\times}10^{615}$ & $3.2978503\mathord{\times}10^{577}$ & $2.8031727\mathord{\times}10^{577}$ & $2.3598929\mathord{\times}10^{615}$ \\
$\mathrm{X}_{-}$ & $1.6399255\mathord{\times}10^{615}$ & $3.2978503\mathord{\times}10^{577}$ & $2.8031727\mathord{\times}10^{577}$ & $1.6399255\mathord{\times}10^{615}$ \\
\end{longtable}\endgroup
\Needspace{260pt}
\noindent Table~\ref{num:pools} gives the multi-period observations for the bearing (B), catalytic wall (C) and exchange pair (X). The change rate $r_a$ and the rate $r_b$ of changes with a fresh receipt combine conditional frequencies with different denominators. The nominal pointwise $p$-values do not adjust for selection. When earlier outcomes determine the number of offers, the success count need not be binomial conditional on the final number of offers. Section~\ref{d:exchangecheck} tests the first-period frequency of changes with a fresh receipt in X on an independent sample. The 778,240 starts in that sample do not enter this table.\par
\begingroup\fontsize{8.7}{11.0}\selectfont\setlength{\tabcolsep}{1.8pt}
\renewcommand{\arraystretch}{1.00}
\begin{longtable}{@{\extracolsep{\fill}}llrrrrrr@{}}
\caption{Pooled observations from the multi-period sample.}\label{num:pools}\\
\toprule \datahead{Plant} & \datahead{Observable} & \datahead{Count} & \datahead{Denominator} & \datahead{Estimate} & \datahead{Predicted} & \datahead{SE} & \datahead{Pointwise $p$} \\\midrule\endfirsthead
\multicolumn{8}{@{}l}{\datahead{Table \thetable}\enspace Pooled observations from the multi-period sample\enspace\emph{(continued)}}\\[4pt]
\toprule \datahead{Plant} & \datahead{Observable} & \datahead{Count} & \datahead{Denominator} & \datahead{Estimate} & \datahead{Predicted} & \datahead{SE} & \datahead{Pointwise $p$} \\\midrule\endhead
\bottomrule\endfoot\bottomrule\endlastfoot
B & first change & $165268$ & $524288$ & $0.315224$ & $0.316597$ & $0.0007095$ & $0.03254$ \\
B & first fresh & $104792$ & $524288$ & $0.199875$ & $0.200907$ & $0.0006317$ & $0.06222$ \\
B & first fresh given change & $104792$ & $165268$ & $0.634073$ & $0.634583$ & $0.001427$ & $0.6679$ \\
B & offers & $1478187284$ & $2329411584$ & $0.634575$ & $0.634583$ & $1.144\mathord{\times}10^{-5}$ & $0.4426$ \\
B & changes given use & $732765848$ & $1468832277$ & $0.498876$ & $0.498906$ & $1.391\mathord{\times}10^{-5}$ & -- \\
\addlinespace[2.25pt]
B & receipt given change & $464994403$ & $732765848$ & $0.634574$ & $0.634583$ & $1.92\mathord{\times}10^{-5}$ & -- \\
B & all receipts & $1478206312$ & $2329411584$ & $0.634584$ & $0.634583$ & $1.133\mathord{\times}10^{-5}$ & $0.9594$ \\
B & receipt given change later & $464889611$ & $732600580$ & $0.634574$ & $0.634583$ & $1.918\mathord{\times}10^{-5}$ & -- \\
B & $r_a$ from all conditional rates & -- & -- & $0.316575$ & $0.316597$ & $1.005\mathord{\times}10^{-5}$ & -- \\
B & $r_b$ from all conditional rates & -- & -- & $0.20089$ & $0.200907$ & $9.106\mathord{\times}10^{-6}$ & -- \\
\addlinespace[2.25pt]
C & first change & $174504$ & $524288$ & $0.33284$ & $0.333405$ & $0.0006537$ & $0.3867$ \\
C & first fresh & $116564$ & $524288$ & $0.222328$ & $0.222317$ & $0.0005744$ & $0.9841$ \\
C & first fresh given change & $116564$ & $174504$ & $0.667973$ & $0.666809$ & $0.001248$ & $0.3026$ \\
C & offers & $1621070182$ & $2431123456$ & $0.666799$ & $0.666809$ & $1.096\mathord{\times}10^{-5}$ & $0.2836$ \\
C & changes given use & $805839118$ & $1611669206$ & $0.500003$ & $0.5$ & $1.356\mathord{\times}10^{-5}$ & -- \\
\addlinespace[2.25pt]
C & receipt given change & $537329276$ & $805839118$ & $0.666795$ & $0.666809$ & $2.071\mathord{\times}10^{-5}$ & -- \\
C & all receipts & $1621102205$ & $2431123456$ & $0.666812$ & $0.666809$ & $1.116\mathord{\times}10^{-5}$ & $0.7599$ \\
C & receipt given change later & $537212712$ & $805664614$ & $0.666794$ & $0.666809$ & $2.066\mathord{\times}10^{-5}$ & -- \\
C & $r_a$ from all conditional rates & -- & -- & $0.333401$ & $0.333405$ & $1.058\mathord{\times}10^{-5}$ & -- \\
C & $r_b$ from all conditional rates & -- & -- & $0.22231$ & $0.222317$ & $9.98\mathord{\times}10^{-6}$ & -- \\
\addlinespace[2.25pt]
X & first change & $172711$ & $524288$ & $0.32942$ & $0.327699$ & $0.0006564$ & $0.007954$ \\
X & first fresh & $113715$ & $524288$ & $0.216894$ & $0.214774$ & $0.0005586$ & $0.000188$ \\
X & first fresh given change & $113715$ & $172711$ & $0.658412$ & $0.655398$ & $0.001063$ & $0.008403$ \\
X & offers & $1567456177$ & $2391670784$ & $0.655381$ & $0.655398$ & $8.609\mathord{\times}10^{-6}$ & $0.07729$ \\
X & changes given use & $779077146$ & $1558086558$ & $0.500022$ & $0.5$ & $1.135\mathord{\times}10^{-5}$ & -- \\
\addlinespace[2.25pt]
X & receipt given change & $510613822$ & $779077146$ & $0.655409$ & $0.655398$ & $1.863\mathord{\times}10^{-5}$ & -- \\
X & all receipts & $1567512643$ & $2391670784$ & $0.655405$ & $0.655398$ & $1.124\mathord{\times}10^{-5}$ & $0.5074$ \\
X & receipt given change later & $510500107$ & $778904435$ & $0.655408$ & $0.655398$ & $1.862\mathord{\times}10^{-5}$ & -- \\
X & $r_a$ from all conditional rates & -- & -- & $0.327705$ & $0.327699$ & $9.224\mathord{\times}10^{-6}$ & -- \\
X & $r_b$ from all conditional rates & -- & -- & $0.214781$ & $0.214774$ & $9.056\mathord{\times}10^{-6}$ & -- \\
\end{longtable}\endgroup

\FloatBarrier\Needspace{14\baselineskip}
\section{Positive windows and observed spill counts}\label{num:windowappendix}

Table~\ref{num:allwindows} gives all forty comparisons in Section~\ref{num:importance}. Each row uses 16 paths per contact. At a fixed $(b,t)$ the same paths supply every row. The columns $i,j$ specify $t=2^i$ and $\varepsilon=2^{-j}$. The signed radius is $m=2^{i+1-j}$. We round all interval endpoints outwards. Intervals for a ratio are computed before rounding the separate costs.

\begingroup\fontsize{8.6}{11}\selectfont\setlength{\tabcolsep}{2pt}
\renewcommand{\arraystretch}{1.08}
\begin{longtable}{@{\extracolsep{\fill}}rrrrrrr@{}}
\caption{Measured bounds at positive tolerance. Each cost is a negative log probability per step.}\label{num:allwindows}\\
\toprule $b$ & $i$ & $j$ & $m$ & $C_A$ & $C_B$ & $C_A/C_B$\\ \midrule\endfirsthead
\multicolumn{7}{@{}l}{\datahead{Table \thetable}\enspace Measured bounds at positive tolerance\enspace\emph{(continued)}}\\[4pt]
\toprule $b$ & $i$ & $j$ & $m$ & $C_A$ & $C_B$ & $C_A/C_B$\\ \midrule\endhead
\bottomrule\endfoot\bottomrule\endlastfoot
4 & 22 & 16 & 128 & $[.27107107\mathord{,}.27150122]$ & $[.06933598\mathord{,}.06934501]$ & $[3.909020\mathord{,}3.915734]$\\
4 & 24 & 16 & 512 & $[.27108121\mathord{,}.27150362]$ & $[.06933634\mathord{,}.06933885]$ & $[3.909514\mathord{,}3.915748]$\\
4 & 24 & 18 & 128 & $[.27139851\mathord{,}.27150362]$ & $[.06933634\mathord{,}.06933885]$ & $[3.914090\mathord{,}3.915748]$\\
4 & 26 & 16 & 2048 & $[.27108375\mathord{,}.27150458]$ & $[.06933643\mathord{,}.06933712]$ & $[3.909648\mathord{,}3.915757]$\\
4 & 26 & 18 & 512 & $[.27140104\mathord{,}.27150458]$ & $[.06933643\mathord{,}.06933712]$ & $[3.914224\mathord{,}3.915757]$\\
4 & 26 & 20 & 128 & $[.27148037\mathord{,}.27150458]$ & $[.06933643\mathord{,}.06933712]$ & $[3.915368\mathord{,}3.915757]$\\
\addlinespace[2.25pt]
8 & 22 & 16 & 128 & $[.10454066\mathord{,}.10494359]$ & $[.02477543\mathord{,}.02478476]$ & $[4.217942\mathord{,}4.235793]$\\
8 & 24 & 16 & 512 & $[.10455889\mathord{,}.10494290]$ & $[.02477597\mathord{,}.02477852]$ & $[4.219740\mathord{,}4.235673]$\\
8 & 24 & 18 & 128 & $[.10484446\mathord{,}.10494290]$ & $[.02477597\mathord{,}.02477852]$ & $[4.231265\mathord{,}4.235673]$\\
8 & 26 & 16 & 2048 & $[.10456345\mathord{,}.10494281]$ & $[.02477610\mathord{,}.02477681]$ & $[4.220214\mathord{,}4.235646]$\\
8 & 26 & 18 & 512 & $[.10484902\mathord{,}.10494281]$ & $[.02477610\mathord{,}.02477681]$ & $[4.231740\mathord{,}4.235646]$\\
8 & 26 & 20 & 128 & $[.10492041\mathord{,}.10494281]$ & $[.02477610\mathord{,}.02477681]$ & $[4.234621\mathord{,}4.235646]$\\
\addlinespace[2.25pt]
16 & 22 & 16 & 128 & $[.03416466\mathord{,}.03448637]$ & $[.00762412\mathord{,}.00763368]$ & $[4.475517\mathord{,}4.523323]$\\
16 & 24 & 16 & 512 & $[.03419300\mathord{,}.03449149]$ & $[.00762487\mathord{,}.00762751]$ & $[4.482855\mathord{,}4.523551]$\\
16 & 24 & 18 & 128 & $[.03441511\mathord{,}.03449149]$ & $[.00762487\mathord{,}.00762751]$ & $[4.511974\mathord{,}4.523551]$\\
16 & 26 & 16 & 2048 & $[.03420008\mathord{,}.03449350]$ & $[.00762505\mathord{,}.00762577]$ & $[4.484805\mathord{,}4.523702]$\\
16 & 26 & 18 & 512 & $[.03442219\mathord{,}.03449350]$ & $[.00762505\mathord{,}.00762577]$ & $[4.513931\mathord{,}4.523702]$\\
16 & 26 & 20 & 128 & $[.03447772\mathord{,}.03449350]$ & $[.00762505\mathord{,}.00762577]$ & $[4.521212\mathord{,}4.523702]$\\
\addlinespace[2.25pt]
32 & 22 & 16 & 128 & $[.00978024\mathord{,}.01009695]$ & $[.00213388\mathord{,}.00214387]$ & $[4.561974\mathord{,}4.731713]$\\
32 & 24 & 16 & 512 & $[.00982863\mathord{,}.01009274]$ & $[.00213486\mathord{,}.00213755]$ & $[4.598089\mathord{,}4.727576]$\\
32 & 24 & 18 & 128 & $[.01001901\mathord{,}.01009274]$ & $[.00213486\mathord{,}.00213755]$ & $[4.687153\mathord{,}4.727576]$\\
32 & 26 & 16 & 2048 & $[.00984072\mathord{,}.01009565]$ & $[.00213510\mathord{,}.00213585]$ & $[4.607420\mathord{,}4.728400]$\\
32 & 26 & 18 & 512 & $[.01003110\mathord{,}.01009565]$ & $[.00213510\mathord{,}.00213585]$ & $[4.696555\mathord{,}4.728400]$\\
32 & 26 & 20 & 128 & $[.01007870\mathord{,}.01009565]$ & $[.00213510\mathord{,}.00213585]$ & $[4.718838\mathord{,}4.728400]$\\
\addlinespace[2.25pt]
64 & 22 & 16 & 128 & $[.00246309\mathord{,}.00274722]$ & $[.00056487\mathord{,}.00057514]$ & $[4.282625\mathord{,}4.863408]$\\
64 & 24 & 16 & 512 & $[.00253550\mathord{,}.00274705]$ & $[.00056608\mathord{,}.00056888]$ & $[4.457065\mathord{,}4.852697]$\\
64 & 24 & 18 & 128 & $[.00267828\mathord{,}.00274705]$ & $[.00056608\mathord{,}.00056888]$ & $[4.708059\mathord{,}4.852697]$\\
64 & 26 & 16 & 2048 & $[.00255360\mathord{,}.00274715]$ & $[.00056638\mathord{,}.00056715]$ & $[4.502531\mathord{,}4.850281]$\\
64 & 26 & 18 & 512 & $[.00269639\mathord{,}.00274715]$ & $[.00056638\mathord{,}.00056715]$ & $[4.754288\mathord{,}4.850281]$\\
64 & 26 & 20 & 128 & $[.00273208\mathord{,}.00274715]$ & $[.00056638\mathord{,}.00056715]$ & $[4.817228\mathord{,}4.850281]$\\
\addlinespace[2.25pt]
128 & 22 & 16 & 128 & $[.00042103\mathord{,}.00072135]$ & $[.00014406\mathord{,}.00015457]$ & $[2.723958\mathord{,}5.007119]$\\
128 & 24 & 16 & 512 & $[.00053335\mathord{,}.00071722]$ & $[.00014551\mathord{,}.00014838]$ & $[3.594566\mathord{,}4.928677]$\\
128 & 24 & 18 & 128 & $[.00064440\mathord{,}.00071722]$ & $[.00014551\mathord{,}.00014838]$ & $[4.343019\mathord{,}4.928677]$\\
128 & 26 & 16 & 2048 & $[.00056143\mathord{,}.00071802]$ & $[.00014588\mathord{,}.00014666]$ & $[3.828170\mathord{,}4.921906]$\\
128 & 26 & 18 & 512 & $[.00067248\mathord{,}.00071802]$ & $[.00014588\mathord{,}.00014666]$ & $[4.585398\mathord{,}4.921906]$\\
128 & 26 & 20 & 128 & $[.00070025\mathord{,}.00071802]$ & $[.00014588\mathord{,}.00014666]$ & $[4.774705\mathord{,}4.921906]$\\
128 & 28 & 16 & 8192 & $[.00056845\mathord{,}.00071791]$ & $[.00014597\mathord{,}.00014619]$ & $[3.888643\mathord{,}4.918080]$\\
128 & 28 & 18 & 2048 & $[.00067950\mathord{,}.00071791]$ & $[.00014597\mathord{,}.00014619]$ & $[4.648334\mathord{,}4.918080]$\\
128 & 28 & 20 & 512 & $[.00070727\mathord{,}.00071791]$ & $[.00014597\mathord{,}.00014619]$ & $[4.838257\mathord{,}4.918080]$\\
128 & 28 & 22 & 128 & $[.00071421\mathord{,}.00071791]$ & $[.00014597\mathord{,}.00014619]$ & $[4.885738\mathord{,}4.918080]$\\
\end{longtable}\endgroup

\Needspace{216pt}
For each row of Table~\ref{num:spillcheck}, $s$ is sufficient to force overlap of the A cost and ratio bounds with their separate forecasts whenever the sample contributes a positive mass and no contributing path spills more than $s$ times. The final column bounds the natural log of the probability of exceeding that sufficient threshold on a single surviving proposal path. These thresholds evaluate the sensitivity of the comparison. They were never applied as stopping or selection rules.

\begin{table}[htbp]
\caption{The eight comparisons in which a hit alone need not force agreement. The notation for the age is as in Table~\ref{num:allwindows}.}\label{num:spillcheck}
\centering
\begin{tabular}{@{}rrrrrr@{}}
\toprule
$b$ & $i$ & $m$ & $s$ & Observed maximum & Upper log bound\\
\midrule
4 & 22 & 128 & 108 & 3 & $-74.95$\\
4 & 24 & 512 & 424 & 6 & $-292.19$\\
4 & 24 & 128 & 122 & 6 & $-82.85$\\
4 & 26 & 2048 & 1686 & 16 & $-1159.74$\\
4 & 26 & 512 & 475 & 16 & $-320.34$\\
8 & 22 & 128 & 124 & 2 & $-86.04$\\
8 & 24 & 512 & 475 & 5 & $-327.53$\\
8 & 26 & 2048 & 1877 & 17 & $-1292.12$\\
\bottomrule
\end{tabular}
\end{table}

\FloatBarrier
\setlength{\parskip}{3.35pt plus .75pt minus .6pt}
\section{What can be inferred from a paid change?}\label{num:history}

Enumerating every outcome in several small systems lets us distinguish survival, a second change, readiness for another demand, and actual replacement of a consumed part. We record these tests separately because a model with a rechargeable work reserve can pass the first three without containing any distinct part that carries out a change.

\subsection{Delayed alignment and repeated requests}\label{num:small}

A routing register starts at zero. There are six sites and a capped work store. On each operation we debit the model cost $\mu$ and any routing charge before the yield. Matching restores up to two work units and one site. A mismatch removes $L$ units and $D$ sites. Both stocks must remain positive. For $d$ holds followed by $k$ changes, the last of which first aligns the device, the required initial stocks are
\[
 e\ge 1+W+(d+k)\mu+(d+k-1)L,\qquad
 q\ge 1+(d+k-1)D ,
\]
where $W$ is the total routing charge. The right sides are the accumulated debits through the last prepayment, plus one. Continuing indefinitely at the match requires $\mu\le2$. With integer charges, the remaining work either never decreases or runs out after at most as many operations as there are units of capacity. For each successful initial route, we followed the device for a further 60 operations.

For a binary switch of cost three, cap ten, $L=D=1$ and $\mu=0$, delays zero through five retained $42,30,20,12,6,2$ of the 60 starts respectively. Under a persistent mismatch, all starts failed within six operations. For the ternary switch $0\to2$, with cap twelve, a direct switch costs six units and two adjacent switches cost two units each. We checked both routes on all 72 starts at each $L,D\in\{1,2,3\}$ and $0\le d\le3$ with $\mu=0$, or 5,184 indicators. At unit losses, the four costs $\mu=0,1,2,3$ and six delays give another $4\cdot6\cdot72\cdot2=3{,}456$ indicators. The viable starts in Table~\ref{tab:model-cost} count the union of the two routes. At $\mu=1$ the two routes already require equal work. At $\mu=3$, service cannot be sustained even after a successful first match.

A second implementation moves individual tokens in each transfer. If $w$ counts waste and $f$ counts four-unit matched packets, $e+q+w-4f$ is invariant and the active and disabled sites sum to six. Of $12\cdot6\cdot3\cdot3\cdot4\cdot3=7{,}776$ proposals over stocks, current and required modes, charge and requested route, 2,412 failed the prepayment test. Of the 5,364 admitted proposals, 1,788 matched and 956 led to failure. Every admitted step balanced and all 3,456 route decisions agreed.

When the required mode is two, the starts $(e,q,c)=(6,2,0),(7,1,0)$ permit only the indirect and direct routes respectively. With shortcut charge seven and $\mu=1$, the corresponding starts are $(8,2,0),(9,1,0)$. For each of the three signal pairs specifying mode two, swapping the viability predictions or their input records reduced survival from one to zero in both comparisons. In the latter test a refused direct request at $(8,2,0)$ can leave a live state $(6,1,0)$ after the charged write and a hold. Neither route is still feasible. The forecasts in this test are supplied to the controller.

\begin{table}[htbp]
\caption{Repeated requests starting with a full work store, one active site and mode zero. Each row gives counts of input words. $R$ is the maximum switch cost, $H$ the epoch length. $J$ counts actual changes. Full means that the work store is full. Ready means that after damage the same policy can serve any next mode different from the current one. The last column also requires $J\ge2$ in the observed word.}\label{num:smallcounts}
\centering\small\setlength{\tabcolsep}{4pt}
\begin{tabular}{@{}lrrlrrrrrr@{}}
\toprule
Modes & $R$ & $\mu$ & $H$ & Live & $J\ge1$ & $J\ge2$ & Full & Ready & Both\\
\midrule
2 & 3 & 0 & 4 & 4096 & 4095 & 4083 & 4096 & 4096 & 4083\\
2 fixed & 3 & 0 & 4 & 1 & 0 & 0 & 1 & 0 & 0\\
3 fixed & 6 & 0 & 4 & 1 & 0 & 0 & 1 & 0 & 0\\
3 & 6 & 0 & 4 or 6 & 6561 & 6560 & 6544 & 6561 & 6561 & 6544\\
3 & 6 & 1 & 4 & 6340 & 6339 & 6323 & 4753 & 6230 & 6213\\
3 & 6 & 1 & 6 & 6561 & 6560 & 6544 & 6561 & 6561 & 6544\\
3 & 6 & 2 & 4 or 6 & 493 & 492 & 476 & 1 & 121 & 112\\
3 & 7 & 1 & 6 & 6501 & 6500 & 6484 & 5067 & 6465 & 6448\\
3 & 7 & 1 & 7 & 6561 & 6560 & 6544 & 6561 & 6561 & 6544\\
\bottomrule
\end{tabular}
\end{table}

Table~\ref{num:smallcounts} counts all $2^{12}$ or $3^8$ demand words for each indicated duration separately. An informed controller directly matches each new mode, except in the two fixed policies. Damage removes four sites \emph{between} successive epochs. Readiness applies that damage once more before the extra request. We propagated multiplicities by physical state and number of actual changes. For example, with $R=6,\mu=2,H=6$, 493 words survive, 476 include two or more changes, and only 112 include at least two changes and leave the device ready for any different next mode. A separate search of reachable states with damage at the end of each edge identified failure words $(2,0,2,0)$ at $(R,\mu,H)=(6,1,4)$, $(2,0,2,0,2)$ at $(7,1,6)$ and $(2,0)$ at charge $\mu=2$ with $R=6$. Repeated alternation incurs the maximum cost, which explains the threshold $H(2-\mu)\ge R$ in the tested region.

At $(4,1,0)$ for the binary case or $(7,1,0)$ for the ternary case with $\mu=0$, a wrong initial routing is fatal. For independent uniform signal pairs $(x,y)$ with demand $x+y\bmod n$, all four binary and all 27 ternary deterministic rules on a single channel succeed with probability $1/n$. Observing both signals allows the controller to meet the demand with certainty. For the repeated tests with $\mu=0$ and $H=4$, four matches restore the one active site to five. Damage then leaves one site, so the first mismatch is fatal in every epoch. With one signal per epoch and fresh independent uniform pairs, even conditional on the past, the probability of matching is $1/n$. The resulting survival bounds are $2^{-12}$ and $3^{-8}$. At $H=6$ a surviving device can start the next epoch with two sites. The same information bound controls perfect matching, but a single mismatch need no longer be fatal. In a separate scripted test with $x$ equal to the epoch index modulo three, the clock and $y$ alone recover the demand.

\subsection{Renewal of two consumed resources}\label{num:stocks}

Now let a change spend $\rho$ work units and a two-component vector $r$ from reviser stocks $U$. Each of $H$ matched operations pays $\mu$ work and receives a packet with credits $(g,a,b)$ to work, maintenance and reviser stocks, clipped at $(E,Q,U)$. Start at $(E,Q-d,U)$ and debit the maintenance damage $d$ after \emph{every} epoch, including the last. Work and maintenance must stay positive, whereas a paid reviser stock may reach zero. A packet contains $1+g+\sum_i(a_i+b_i)$ units unless held fixed in a control. Unused units and all losses go to waste.

We followed alternating requests to failure or repetition of the same stocks and routing. The grid used $(Q,U)=((3,4),(1,2))$ or $((5,5),(2,2))$, $a,b$ independently in $\{(1,1),(1,0),(0,1)\}$, $d=(j,1)$ for $j=1,2,3$, $r=(k,1)$ for $k=1,2$, and
\[
 E\in\{5,8,12\},\quad H,\rho\in\{2,4,6\},\quad
 g\in\{1,2,3\},\qquad \mu\in\{0,1,2\}.
\]
Of 26,244 configurations, 832 returned after two epochs, with all opening resources restored at each boundary. In order of the first guard to fail, 4,374 had invalid starts, 4,698 failed the change-work test, 6,738 and 2,224 failed the first and second reviser tests, 3,164 failed during service and 4,214 failed after damage. This partition agreed with the conjunction
\[
 E>\rho+\mu,\quad Q>d,\quad U\ge r,\quad H(g-\mu)\ge\rho,\quad Ha\ge d,\quad Hb\ge r.
\]
Under the stated clipped credits these inequalities restore the opening stocks. Alternation drains any deficient component. If the credits are only upper bounds, discarding every packet is admissible and can cause failure at the first damage event.

For $E=12$, $Q=(6,6)$, $U=(5,5)$, $H=\rho=4$, $\mu=1$, $g=2$, $d=(4,4)$ and $a=b=r=(1,1)$, a thousand changes consumed 28,000 external units. Each changed epoch credited $(8,4,4,1,1)$, offsetting the debits exactly. With seven-unit packets and $b=0$, six epochs without a change give the same observations as with renewal. Forced alternation allows five changes and blocks the sixth. Removing the first maintenance credit causes failure at the first damage event. Increasing $\mu$ to two blocks the third change.

Reducing both maintenance caps to five makes the first mismatch lethal. For uniform modular signals as above, the paid joint rule completed all $n^{2h}$ histories. For $(n,h)=(2,5),(3,3),(4,2)$ the respective totals were 1,024, 729 and 256. At least one change occurred in 992, 702 and 240 histories, respectively. The corresponding counts for at least two changes were 832, 540 and 144. A free single-channel rule and a free stale rule each completed just 32, 27 and 16 histories. Every stale survivor had stayed in mode zero. All surviving states could serve a different demand with a correct fresh signal. A twelve-epoch alternating control began with one hold and completed eleven changes, failing on increased running cost or removed renewal. With joint prior $1/10$ and ternary competitors surviving independently at $1/3$ per epoch, the fraction of joint controllers among eight-epoch survivors is $729/730$.

To check the role of the focal port we sorted packets by value, retaining port labels for one intervention. Across all permutations for $n=2,\ldots,5$, the correct port succeeded $n!$ times, a different port never succeeded and a fixed unlabelled guess succeeded $(n-1)!$ times. The label is supplied. The counts give no evidence of learning which port belongs to the device.

\subsection{Reachability, successful entry and funded service}\label{num:graphs}

For four labelled vertices with no loops, consider the $2^{12}=4{,}096$ directed graphs. An edge from an active to an absent vertex offers a unit-rate activation. Vertex zero also has a basal activation clock. The last vertex enables installation. Charging requires both installation and vertex zero. These clocks and washout all have unit rates. The store holds one unit. Successful entry requires all vertices and both flags before washout. In the absence of decay, six additions suffice and every successful path makes exactly six. If $d$ additions are enabled, each receives probability $1/(1+d)$, counting distinct edges even with the same destination.

Propagating these masses across the six layers gives mean entry probability $23771/921600$ under fair independent edges. Transitive closure identified 2,432 graphs in which every vertex was reachable from zero and 1,606 strongly connected graphs. In 2,128 graphs every vertex was reachable from zero and an incoming edge could repair any isolated single-vertex loss, including loss of the root. The rooted fraction $19/32$ is below the fraction $343/512$ in which each nonroot has an incoming edge. Rootedness characterises positive entry here. Activation must propagate from the root and a spanning activation tree followed by installation and charge has positive probability.

On the directed three-cycle, add unit-rate removal of each active vertex and keep the flags after removal. The 31 transient first-step equations, strictly diagonally dominant by washout, give entry mass
\[
 10732893893/1630472900820>13^{-5}.
\]
It falls to zero without the basal clock or with the link to vertex two removed. Two samples of 120,000 trials gave 764 and 795 successful entries. In the second sample we selected uniformly among ten clocks and repeated the draw whenever the selected clock was disabled. Conditional on $d$ enabled clocks, each is chosen with probability $1/d$ after retries. This procedure checks the jump law alone.

In a separate trace the store holds \emph{two} units and must be full to change. Each activation accepts three units, installation and charging two apiece. A shifted regime with the old route exhausts the stock in two uses. A successful switch spends one work unit and the last vertex. The preceding vertex supports replacement from a fresh three-unit packet. After ten charge--use pairs, an additional charge pays for a reversal. Replacement, charge and use leave one stored unit and all vertices present. In total the system accepts 45 units and discards 40 as waste. Adding a charge, a third switch, replacement and another charge restores full work, with 52 units accepted and 46 discarded. This trace requires compatible inputs. The one-unit entry experiment cannot run this actuator, and positive probabilities for arbitrarily long finite prefixes alone give no positive lower bound for infinite survival.

\paragraph{Retention and selection.}
For a four-place ternary slot, begin at $(12,2,2,5,5,0)$ in the order work, two maintenance stocks, two reviser stocks and mode. Four attachments cost four work units, the first also disabling one unit in each of the first maintenance and reviser stocks. Pay four work units and $(1,1)$ for the change. With $\mu=0$, four packets of size eight with credits $(2,2,1,1,1)$ restore all stocks before damage. Every word ends at $(12,2,2,5,5,1)$. All 81 labels then complete a thousand further changes with a direct response to the demand and $\mu=1$, accepting 32,032 units including the first service. A controller given the physical transition law also finds a unique successful choice at every one of these requests. Full-resource controls succeed at $\mu=0,1$ and fail at the third request at $\mu=2$. The direct response succeeds independently of the stored word.

The designated string $(2,0,1,2)$ has probability $1/81$ under independent uniform writing. Drawing four symbols and, independently, expanding a uniform integer in base three gave 109 and 125 occurrences in 10,000 starts each. For 100 independent cores the no-hit probability is $(80/81)^{100}$. With a preceding independent entry of probability $5/11$ the target mass is $5/891$ per start and the no-hit probability becomes $(886/891)^{100}$. If the target survives ten challenges with certainty and every other start survives with probability at most $3^{-10}$, its share among survivors is at least $295245/296131$. When failed entry leads to absorbing dissolution, the competitor mass reaching the challenge is only $400/891$. Assigning survival $3^{-10}$ to that mass gives $59049/59129$. Under the matched direct response every label survives and the fraction stays $1/81$. The large enrichment requires a survival advantage.

We compared all six pairs of the four subprobability vectors $(1,0),(0,1),(2,0),(0,0)$ divided by two. A coordinate on which two vectors differ, tested against the midpoint of its two values, separates them. For two fair bits, the probability of two ones is $1/2$ under perfect correlation and zero under perfect anticorrelation. Its separating level is $1/4$. The corresponding level for certain versus impossible service under a port swap is $1/2$. These rational calculations presume access to the relevant intervention.

\paragraph{Sure safety and entry into a safe set.}
We sampled 180 networks of two to four states, two actions per state, with positive integer weights on the sampled successors, allowing failure. We formed the union of all subsets in which each member has an action supported inside the subset. Each member retains such an action in the union. For every fixed stationary rule, exact rational systems gave failure and entry probabilities separately. States with no path to the target were assigned zero. In the remaining transient system a finite power of the restricted matrix contracts because every state has a finite path of positive probability to a target. Across 1,720 policies, the maximum entry probability and the minimum failure probability summed to one at each of the 548 starting states. Of these, 170 had optimal survival probability one, 319 had probability zero and 59 had an intermediate probability. Seventy-seven networks had a nonempty safe set. A policy chosen to reach that set can be followed by a safe policy after arrival.

For the single maintenance and single reviser reduction we searched all reachable states under both aligned requests. Failure on a reachable edge gives a finite path of positive probability under full support. With no such edge, every future request can be served. The grid used
\[
\begin{gathered}
 E\in\{4,6,8\},\quad Q\in\{3,5\},\quad U,a\in\{1,2\},\quad
 H,\rho\in\{2,4\},\\
 g\in\{1,2,3\},\qquad \mu,b\in\{0,1\},\qquad d\in\{1,3\},\qquad r=1.
\end{gathered}
\]
Of 160 distinct sampled settings and a separate anchor, 46 passed. On the full grid, 510 of 2,304 settings passed. Duplicating the two scalar stocks with identical updates preserves their equality in the vector implementation. The enlarged accounting packet is auxiliary to that projection. Neither safety calculation requires even one change. Conversely, an independent catastrophe with probability $.01$ per period gives a survival probability of $.99^{10}$ through ten periods and zero over an infinite horizon, with 99 successful periods in expectation. A single fair jump to permanent safety or failure has survival probability one half from a state outside the sure set.

\subsection{Three ensemble measurements}\label{num:ensemble}

\paragraph{Growth under imposed switching.}
For a two-dimensional linear generator with diagonal $(u-q,v-q)$ and off-diagonal $q$, interchange the diagonal entries every $t$ units of time. With $r^2=(u-v)^2/4+q^2$ the predicted log growth per unit time is
\[
 (u+v)/2-q+t^{-1}\operatorname{asinh}\bigl(q\sinh(rt)/r\bigr).
\]
Across 250 inputs the largest absolute errors of the binary64 expression and an eigenvalue calculation were below $6.51\,10^{-16}$ and $3.50\,10^{-13}$ respectively. We used the quadratic formula to enclose the largest eigenvalue of the two-factor product. For the nonlinear density $x'=Ax-(\mathbf 1^\top x)x$, the lift $y'=Ay$, $z'=\mathbf 1^\top y$, $y(0)=x(0)$, $z(0)=1$ gives $x=y/z$. In each matrix exponential we shifted the diagonal by six, removing the scalar exponential in the final exponent or ratio. The resulting matrices are nonnegative on the grid. For the shifted time-scaled norm at most 36, summing through degree 188 with directed 256-bit arithmetic leaves an entrywise error at most $36^{189}\,190/(189!\,(190-36))$ from the omitted terms.

At $(u,v,q)=(2,-2.8,1/4)$, $x(0)=(.1,.1)$, half-periods four and one give rates $1.1961959920358545$ and $-.1037197807401415$. At 40 slow periods the density sum is $1.7422515470609473$, with last change below $10^{-6}$ in the sum of absolute differences. At 120 fast periods it is $1.836461670374\,10^{-12}$. Independent half-period normalisation by
\[
 x\longmapsto
 \frac{\exp(tA)x}{1+\mathbf 1^\top A^{-1}(\exp(tA)-I)x}
\]
at 512 bits gave overlapping enclosures. A Runge--Kutta integration with relative tolerance $10^{-10}$ and absolute tolerance $10^{-12}$ gave $2.240966994439113\,10^{-11}$ in the fast case. This passes a cutoff of $10^{-6}$ and an absolute error test at $10^{-8}$, yet its relative error exceeds eleven. Reducing the absolute tolerance to $10^{-16}$ and $10^{-20}$ lowered that error below $.00055$ and $7.9\,10^{-8}$ respectively. Using the binary64 input values changes the reference by less than $1.45\,10^{-14}$ in relative terms. The measured rate concerns growth with an imposed switch.

\paragraph{Available directed templates.}
Use independent directed edges of probability $p=4\log(n)/n$ and write $q=1-p$ locally. The required independent gates, including the stipulated initiation indicator, have joint probability
\[
 G_n=\tfrac45\tfrac7{10}\tfrac1{16}\tfrac35
 \bigl(1-(2/5)^{n-1}\bigr)\bigl(1-(7/10)^n\bigr)^5 .
\]
An incoming cut bound gives the lower prediction $G_n(1-2/(n-1))$ at the tested sizes. For a sharper comparison let $w_j$ be the probability of strong connectivity on $j$ vertices at this same $q$. Inclusion--exclusion over source components yields, with $A_0=1$,
\[
 A_j=-\sum_{k<j}\binom jk q^{k(j-k)}A_k,\qquad
 w_j=-A_j-\sum_{b=1}^{j-1}\binom{j-1}{b-1}w_bq^{2b(j-b)}A_{j-b}.
\]
Indeed $A_j$ sums over partitions of the labelled set the products of $-w_{|B|}q^{|B|(j-|B|)}$ over blocks $B$. Source components are disjoint and every nonempty graph has one. Grouping by their union gives the first identity. Isolating the block containing label one, with both directions forbidden across its cut, gives the second. At $q=1/2$, $w_4=803/2048$, as in the direct enumeration. We evaluated the recurrence rationally at 100-bit dyadic bounds on $q$ and used monotonicity in the edge probability.

At $n=9,20$, $w_n$ is $.999999999998350827$ and $.999998855044290037$, respectively. The two lower predictions are approximately $.0128100853$ and $.0187146300$, while the two products $G_nw_n$ are $.0170801137$ and $.0209163272$. The samples gave 1,754 and 2,160 successes in 100,000 trials each. These are counts of available templates. Completing a trajectory before loss would require an additional timing law.

\paragraph{Survival of independent family lines.}
If the chance of an opportunity before loss is $a$, the chance of resetting the parent after an opportunity is $b$ and independent qualification has probability $\sigma$, the raw count has generating function $F(s)=1-a+as(1-b+bF(s))$. The qualified count has generating function $F(1-\sigma+\sigma s)$ and mean $a\sigma/(1-ab)$. Iteration from zero increases to the least fixed point. With all three probabilities strictly between zero and one, one root is one and the other follows by the product of the roots of the cleared quadratic. Thus the survival probability is zero when the mean is at most one and otherwise equals $(a\sigma+ab-1)/(ab\sigma)$. The exact pairs of mean and survival are $(55/21,17/25)$ for $a=b=10/11,\sigma=1/2$ and $(1/3,0)$ for $a=b=\sigma=1/2$. Survival of a family does not entail continued service by the founding individual.

\subsection{The source of repair and the effect of a cut}\label{num:cuts}

Section~\ref{phys:portassay} defines the four stocks $(K,M,E,P)$ and the six interventions. For unit supply rate and $T=2$, Table~\ref{num:cuttable} starts from $(0,1,2,2)$. The first crossing of $K$ above its initial damaged level is recorded once, with its source. We also count actual $E$ inflows. A positive functional pair with the pacing port active gives a possible work route. Immediate inflow also requires space at the work store. With $K$ initially absent, an observed inflow must occur after a recovery.

\begin{table}[htbp]
\caption{Recovery, occupancy and work uptake after loss of $K$. The first five columns of numbers are probabilities. The last is the expected number of $E$ inflows by $T$. Pair, Route and Space refer to the endpoint. Space requires the route and $E<2$. Any gives the probability of at least one inflow.}\label{num:cuttable}
\centering\small\setlength{\tabcolsep}{3.5pt}
\begin{tabular}{@{}lrrrrrr@{}}
\toprule
Treatment & Recovery & Pair & Route & Space & Any & Mean\\
\midrule
Internal & .899378783 & .699228054 & .699228054 & .188596945 & .829720441 & 3.054785225\\
External & .900664694 & .845711914 & .845711914 & .060844572 & .541939317 & .815978916\\
Mixed & .900477770 & .834415688 & .834415688 & .125606651 & .847992467 & 2.315249970\\
Builder off & 0 & 0 & 0 & 0 & 0 & 0\\
Pacing off & .899378783 & .418173790 & 0 & 0 & 0 & 0\\
Disabled & 0 & 0 & 0 & 0 & 0 & 0\\
\bottomrule
\end{tabular}
\end{table}

The internal and external systems have similar recovery probabilities, with opposite sources. External building has higher functional occupancy at $T$ and lower probability of any uptake. In the mixture the internal and imported first-crossing probabilities are $.449689392$ and $.450788379$. Retaining both routes, the internal route alone, the external route alone or neither gives recovery probabilities $.90047777$, $.80101755$, $.80390407$ and zero. Removal effects differ from first-source probabilities because another route can substitute. With initial $K=1$ the recovery probabilities in table order are $.894411475$, $.953507469$, $.947346700$, zero, $.726661744$ and zero. Here a fall to zero followed by a rise to one has yet to reach the target. An initially full sham has no upward target. Even in the disabled severe treatment, material is still present at $T$ with probability $.496585304$.

\begin{table}[htbp]
\caption{Paired compartments starting at $(1,1,2,0)$ on each side. Both must have positive $K,M$ at $T=5$. The last column subtracts the zero-port probability from the twenty-port probability before rounding.}\label{num:paircuts}
\centering\small\setlength{\tabcolsep}{3pt}
\begin{tabular}{@{}lrrrrr@{}}
\toprule
Supply & 0 ports & 1 & 5 & 20 & Difference\\
\midrule
.05 & .007139966668 & .008866308107 & .016957696301 & .062309989483 & $+.055170022814$\\
2 & .636744351258 & .635423507591 & .630139451323 & .610600243697 & $-.026144107562$\\
\bottomrule
\end{tabular}
\end{table}

Table~\ref{num:paircuts} shows a sign reversal when external supply increases. With twenty ports, the mean numbers of crossings are $1.803415981725$ and $1.832350277735$ and the probabilities of at least one crossing are $.701000793061$ and $.811423178171$ at supply rates $.05$ and $2$, respectively. Fixed-time sampling by exponential holding and categorical jumps gave effects $+.05365$ and $-.02890$ for 20,000 trajectories per extreme setting. The nominal pointwise half-widths from 1.96 times the independent two-sample standard errors were $.00349$ and $.00949$. The enclosed probabilities fix both signs without a normal approximation. The donor spends work and an external feed supplies the recipient. The effects apply to this specified open system.

\paragraph{Which components respond to each other?}
From $(1,1,2,2)$ we compared marginal presence probabilities after depleting each stock or closing either port separately. Absolute changes give directed weights on the four stocks and two controls, with zero diagonal. The mutual merge level is the highest threshold allowing mutual reachability. A subset's gap is its smallest internal merge level minus its largest external level. We evaluate both at lower and upper weights and cross the bounds on subtraction. External controls have no return paths. Symmetry under exchange of $K,M$ settles structural ties. Separated bounds or disabled channels fix the remaining order. All $12\cdot56=672$ subsets of sizes two through five across settings gave the same positive-gap classifications as direct maximum--minimum closure.

At $T=2$ with unit supply, the mutual level and gap for $K,M$ were $(.129946699,.072763444)$ internally, $(.094026306,.094026306)$ externally and $(.096732348,.087414498)$ in the mixture. At times $.5$ and five, the internal gaps were $.002664099$ and $.074519924$, the external gaps $.063869062$ and $.091672931$. At $T=2$ and supplies $.05$ and two the internal gaps were $.067127955$ and $.066993791$ while the external gap stayed $.094026306$. Positive reciprocity alone therefore leaves the source of building work unresolved.

For comparison, 100 permanently open independent ports, each giving an absorbing event with probability $.01$, have a whole-cut effect $1-.99^{100}$ and a single-port removal effect $.01(.99)^{99}$. The equivalent integrated hazard is $-100\log(.99)$. That replacement preserves the unmarked absorbing law under matched total rates. In the paired test donor and recipient stocks can close a port.

\paragraph{Numerical bounds.}
We independently enumerated the transitions on 81 or 6,561 states. All rates were integer multiples of $1/40$ and exit rates at most 64. Given generator $G$, the matrix $P_*=I+G/64$ is stochastic with denominator 2,560. Alongside the ordinary chain, we evolved a chain absorbed at the first marked transition. Coincident increments retain their channel labels. Summing one-step marked rewards against the ordinary chain counts repeated events. Added self steps carry no mark.

At each step we summed transition products before rounding destination masses down to multiples of $1/S$ with $S=2^{80}$. By positivity the mass deficit $\delta_j$ bounds the error for any event at step $j$. For accumulated rewards the error is at most $j(\delta_j+1/S)$ by monotonicity of the deficits. With $\lambda=64T\le320$, sum the series for $\exp(\lambda)$ through order 800 and add
\[
 \frac{\lambda^{800}}{800!}\,\frac{\lambda}{801-\lambda}
\]
as an upper tail bound. Taking the reciprocal of the upper enclosure gives lower Poisson weights after multiplication by $\lambda^j/j!$ and rounding down. The missing mass bounds the residual event probability. For the expected count use $\lambda-\sum_j j\underline p_j$, since at most $j$ events can occur in $j$ steps. The endpoint and mark enclosures have width below $10^{-12}$. Across 1,722 comparable quantities, including the intervention calculation, direct numerical values differed from the enclosures by less than $6.67\,10^{-15}$ in absolute value.

\subsection{Sampling checks for these small systems}\label{num:smallerror}

For the six interventions, we sampled 10,000 paths per treatment and initial dose and another 100,000 per severe internal and external arm. Each of the four route settings had 10,000 paths per arm in each of three building regimes. On the paired grid, each setting had 5,000 paths, with separate samples of 20,000 at zero and twenty ports. The graph and word counts include their denominators. The sampled networks, stock settings and 250 growth inputs define deterministic calculations and give no estimate of natural prevalence.

We compared 330 marginal estimates with exact values or rigorous bounds. For independent draws within a run, the absolute error of a Bernoulli frequency exceeds its Hoeffding radius $\sqrt{7/N}$ with probability at most $2e^{-14}$. For up to 2,048 marginals, the probability of any such miss is at most $4096e^{-14}<.00341$ even with dependent estimates. A single comparison has power at least $1-2e^{-14}$ at departures of twice the radius or more from the tested enclosure. Very rare events remain hard to detect.

Through time five the cross intensity is at most one. A dominating Poisson count of mean five bounds mean loss from truncation at 40 by $5(5e/39)^{39}<10^{-12}$. We used radius $40\sqrt{7/N}+10^{-12}$ and added at most $120{,}000(5e/40)^{40}$ to the family error for any truncation across paired runs. Individual counts are unavailable for a pathwise test. All 330 estimates met their error bounds. Each stream counts once, even if evaluated repeatedly.
\FloatBarrier
\endgroup

\addtocontents{toc}{\protect\contentscontinuation}
\bookpart{basis}{Constitution and the origin of a new capability}
{The boundary of an individual and the apparatus it uses can form, deteriorate or separate. These results identify the physical observations needed before assigning a service or revision mark.}
{The finite mechanisms in Parts~\ref{part:renewal} and~\ref{part:construction} specify that boundary directly. In a reaction network there may be several defensible choices. We therefore vary the boundary and the challenge family explicitly. Existence of an eligible route, its completion by a deadline and its repeated use are separate properties.}\label{sec:constitutive-basis}
\begingroup
\setcounter{table}{0}\renewcommand{\thetable}{S\arabic{table}}\renewcommand{\theHtable}{ext.\arabic{table}}
\newcommand{\Prb}{\mathbb P}
\newcommand{\K}{\mathcal K}
\newcommand{\T}{\mathcal T}
\newcommand{\C}{\mathcal C}
\newcommand{\Ssafe}{\mathcal S_{+}}

\section{Which organisation survives a change?}\label{ext:222}
\label{sec:emergence}

Three physical properties distinguish the cases considered here. A basal organisation $\mathsf B$ has an integrated material history and is either active or preserved with an internal route to reactivation. Reconstruction $\mathsf K$ restores a role in the same operating mode. Revision $\mathsf R$ changes the mode. Revision is renewable if the successor retains or regains the ability to revise. We call this property self-revising continuity (SRC) when the same lineage carries it through the specified challenges. The hypothesis $H_{\rm L}$ identifies living status with this capacity. To test its necessity and sufficiency, we must classify living status independently of the physical tests in this part. In the notation of this part, $B$ can denote the declared boundary and $E$ the capacity of an individual work store.

A \emph{revisable core} must meet two conditions. First, an internally supported material organisation harvests work and repairs components indispensable to its operation. Second, it retains a repeatable, internally funded capacity to change an enabling constraint through declared challenges. The system must restore any revision machinery that it consumes or disables. A lossless reviser can remain available without replenishment. A finite, externally assembled stock of switches cannot supply this capacity through arbitrarily many required changes. Definition~\ref{def:v6-renewable-continuity} fixes the operational scope of this capacity. It is not a definition of basal living status.

\subsection{Physical observables}\label{ext:229}
\label{sec:physical-predicates}

Fix an open, nonexplosive material process with inventories, a bounded
on-board work store, environmental reservoirs, marked reaction events,
and any declared continuous transport or diffusion coordinates. Its
reaction channels have specified stoichiometries and propensities. Its
continuous flow characteristics are likewise fixed independently of a
life or mind label. The state space is a declared Polish space, including
finite and countable discrete spaces as special cases. A system boundary
and observation time scale are specified as part of the physical
experiment, not chosen by optimising a life score.

\begin{definition}[Calibrated usable work]\label{loc:core-physical-33}
\label{def:physical-work}
At physical state \(x\), disconnect external fuel reservoirs for calibration. Let \(e(x)\) denote the work available from the on-board store relative to its depleted reference state, as measured with the specified extraction apparatus. This may be a
chemical, electrical, or mechanical store. Index every measured
external work-transfer event by \(j\), including transfers from chemical, optical, electrical and mechanical sources. Let \(F_j\) be the available exergy
of its source relative to the declared reservoirs and bath, and let
\(H_j\) be the actual work-equivalent delivered to the internal budget,
whether stored or immediately spent on assembly. Microscopic
increments may fluctuate, so no per-event
bound \(H_j\le F_j\) is assumed in the broad stochastic class. The
independently calibrated signed continuous transfer record
\(H_{\rm cont}(t)\), with \(H_{\rm cont}(0)=0\), accounts for any
work-equivalent transfer between marked events. It may include a measured power component of finite variation and a stochastic exchange component. The physical model specifies the drift and fluctuation law. Neither can be chosen as a residual to force the balance to hold. The continuous transfer record is zero in pure jump models.
The transaction balance includes every debit:
\begin{align}
 e_t={}&e_0+\sum_{j:\,t_j\le t}H_j
       +H_{\rm cont}(t)
       -W_{\rm run}(t)-W_{\rm repair}(t)-W_{\rm assemble}(t)
       \notag\\
      &-W_{\rm revise}(t)-W_{\rm model}(t)-W_{\rm loss}(t)
        -\Sigma_e(t).
 \tag{\thesection-P1}\label{eq:physical-work-ledger}
\end{align}
Here \(W_{\rm loss}\) records leakage and uncategorised dissipation, while
\(\Sigma_e\) separately records measured unused work spilled at the store
cap. Measure each transaction independently of survival or task reward.
Count each measured input to the internal work budget once, including
work spent directly on assembly, repair or revision. Record its use
once in the corresponding debit. Exclude waste exported before
delivery to that budget from both input and spill. Material free energy stored in newly activated
components is charged to repair or assembly. A realisation must also
satisfy the microscopic first law and have nonnegative mean entropy production. These conditions constrain ensemble work extraction. Equation \eqref{eq:physical-work-ledger} alone is an accounting identity. In stationary hybrid classes, the mean continuous
input flux contributes alongside packet input to \(\overline G\) whenever it is
integrable. In a bounded packet-converter subclass one may
add the stronger channel condition \(0\le H_j\le F_j\).
\end{definition}

With a single isothermal bath, a common initial and final Hamiltonian
and Gibbs distribution \(\pi\), the mean first law and entropy inequality
bound net mean work output, including the cost of the controls, by
\(k_{\mathrm B}T[D(\rho\Vert\pi)-D(\rho_{\rm final}\Vert\pi)]\)
when the free energies are finite. The initial excess
\(k_{\mathrm B}T D(\rho\Vert\pi)\) therefore suffices as an upper bound. For a driven system with several reservoirs, a universal scalar potential cannot replace the individual chemical work fluxes. The calibrated store and packet exergies do not define
usable energy by how long the system remains viable.

\begin{definition}[Material constraint at a declared time scale]\label{loc:core-physical-86}
\label{def:material-constraint}
Partition a measured mesoscopic state into a process coordinate \(Y\),
an on-board material coordinate \(C\), and remaining coordinates \(R\).
At a declared scale \(\tau>0\) and tolerance
\(0<\varepsilon<1/2\), \(C\) is a material constraint on \(Y\) if:
\begin{enumerate}
\item when an admissible diagnostic clamp holds \(C=c\) with \(R=r\) and
the environment fixed, the resulting process generators satisfy
\(Q_Y^{c,r}\ne Q_Y^{c',r}\) for some physically available \(c\ne c'\);
\item without a revision trigger, conditional on a declared matched
initial state \((Y_0,R_0,C_0)=(y,r,c)\),
\(\Pr(T_{C\ne c}>\tau)\ge1-\varepsilon\) for each selected
configuration, while \(Y\) changes during \([0,\tau]\) with probability
greater than \(\varepsilon\) in at least one matched state.
\end{enumerate}
The first condition is an intervention on reaction rates, not a renaming
of a state variable. The second specifies the time scale on which the constraint acts. Neither condition implies that the constraint is alive, beneficial or self-maintained.
\end{definition}

An internally installed catalyst, membrane permeability, routing
coupler, or electronic switching network can meet this definition.
An externally set temperature may change rates but is not an on-board
material constraint of the selected system. If the experiment cannot vary a proposed coarse variable independently enough to compare rates, the evidence is insufficient to establish the criterion.

\begin{definition}[Endogenous revision and regeneration]\label{loc:core-physical-115}
\label{def:physical-revision}
A revision is an enabled internal reaction or finite reaction path
\(\gamma:c\leadsto c'\) that changes the measured process generator of
Definition~\ref{def:material-constraint}, debits a positive amount
\(\rho(\gamma)\) from the internal work budget in
\eqref{eq:physical-work-ledger}, and retains an unbroken material
lineage as defined below. It may be triggered by an environmental
signal, but the transition occurs through an internal channel and draws on the internal work budget.
Accepted fuel may pay this debit in the same event rather than first
charging the on-board store.
Let \(u_i\) denote any measurable active component required for revision,
with pathwise inventory
\[
u_i(t)=u_i(0)+B_i(t)-R_i(t)-D_i(t)-\Sigma_{u_i}(t),
\qquad u_i(t)\ge0,
\tag{\thesection-P2}\label{eq:physical-reviser-ledger}
\]
where \(R_i\) counts consumption by revision, \(D_i\) losses from other causes of inactivation,
\(B_i\) the gross fuel-paid restoration allocation of internally enabled
reactions, and \(\Sigma_{u_i}\) the part not incorporated because a
physical capacity cap is reached. Actual restoration is
\(B_i-\Sigma_{u_i}\).
Regeneration of revision capacity means that an internally powered,
same-lineage reaction path restores the physically depleted capacity to
perform a later revision. The restored component need not contain the original atoms. A proposed
lossless reviser may have \(R_i=D_i=0\) throughout the observation period. In that case the capacity persists without requiring a positive \(B_i\).
\end{definition}

\begin{prop}[Pathwise depletion bound]\label{loc:core-physical-146}
\label{prop:physical-depletion}
Under the closed component account \eqref{eq:physical-reviser-ledger}, if every required revision consumes at least \(r_i>0\) units of a finite
revision component \(u_i\), and no endogenous reaction restores that
component, then on every sample path the number of completed required
revisions by any time is at most \(\lfloor u_i(0)/r_i\rfloor\), regardless
of stochastic rates, prediction quality, or work available elsewhere.
\end{prop}
\begin{proof}\label{loc:core-physical-154}
In \eqref{eq:physical-reviser-ledger}, \(B_i(t)-\Sigma_{u_i}(t)=0\)
and \(D_i(t)\ge0\).
After \(N\) required revisions,
\(u_i(t)\le u_i(0)-Nr_i\). Since \(u_i(t)\ge0\), the bound follows.
The argument does not assume a finite Markov state space or a policy.
\end{proof}

\begin{definition}[Autogenous material lineage]\label{loc:core-physical-162}
\label{def:physical-lineage}
First construct a time-directed hypergraph that records the origins of all traced material components and events. Only then identify which components belong to the organisation. Between marked reaction events or specified completion times for continuous repair or revision \(k\), material trajectories carry
retention edges. A production event has one parent hyperedge containing
\emph{all} jointly required internal reactants, catalysts, and retained
templates. Its work and external-port marks are retained. The completion times record any continuous revision or repair that changes a
material role. At each \(k\), tag the internal components \(O_k\)
identified by the assay-relative constitutive-role profile of Section~\ref{sec:o12-constitution}. A protected template or spore component
can therefore preserve an ancestry claim without current metabolism.
Fuel and passive
feedstock may supply matter and exergy but have no organisational
ancestry edge. Record an active external builder as a distinct type of parent. For a completed organisation
at \(k_0\), let \(D_k\subseteq O_k\) be the smallest family containing
\(O_{k_0}\) and closed under actual retention and under those production
edges that require at least one earlier internal organisational parent, have \emph{all} such parents
in the family and use no active external builder. An assembly from feedstock alone can found a new root. To see the distinction, follow one parent backwards at each production. In a finite record this gives a path to the root, while the test on all parents also excludes an unacknowledged second lineage.
The resulting test gives a strict \emph{fully autogenous} descent certificate. A
\emph{claimed successor organisation} at time $k$ is a specified
nonempty collection $A_k\subseteq O_k$ of constitutive material components
together with its measured current operative relations, including
the internal and external work transactions that sustain activity,
or a protected collection and an endogenous positive-rate restart
path to such activity. A \emph{basal support witness} for $A_k$ is a
finite reaction/retention record realising those present relations
(or that restart path) with their work debits and material guards.
It does not require the future capacity for ordinary repair,
constraint revision, or reviser restoration. These are additional,
separately testable capacities of a descendant-supported organisation.
Before applying any life or lineage label, use the declared reaction laws and removal interventions to determine which internal reactants, catalysts and retained templates are required. Fuel and passive
feedstock need not have organisational ancestors.

We say that $A_k$ has \emph{fully autogenous support by descendants of $O_{k_0}$} if it has a basal support witness with nonempty organisational support satisfying the following conditions. Each required organisational
reactant, catalyst, and retained template must belong to the descendant set at its time of use. Along a
prospective restart path, each newly formed organisational component
must have an actual or registered prospective production hyperedge
with at least one required earlier organisational parent and \emph{all} jointly required internal organisational parents recursively supported
by that descendant set on the same path, with no active external builder. Here retained components use retention edges.
For a dormant stage, the protected descendant and its
descendant-supported restart record replace currently active operation.
An unrelated apparatus assembled alongside a descendant remnant is
therefore not a successor merely because the remnant remains present.

This strict certificate of unbroken fully autogenous support through
$k_1$ requires a descendant-supported active or protected
basal support witness at every intermediate marked time $k_0\leq k\leq k_1$.
For continuous processes the certificate also covers the intervening intervals.
It also requires the claimed terminal organisation $A_{k_1}$ itself to have support from descendants. The certified lineage ends for that claim when
no such witness exists. A later independent basal assembly at the same
location begins a new claim even if an old component remains nearby.
Division can give
two descendant-supported branches. For a fusion requiring independent
organisational parents, one can certify ancestry from the union of the
parent organisations. Separate individual identity after fusion needs
an additional physically declared criterion. Likewise, a daughter branch
does not thereby become numerically identical to its parent, and
ancestry alone neither proves biological life nor fixes the time of death.
The more general lineage atlas below permits a typed imported part to
join an already continuing organisation while retaining a record of the part's external origin. Neither this strict certificate nor a
freely assigned symbol $\ell$ determines numerical identity.

\end{definition}

\paragraph{Why a surviving remnant is insufficient.}
Suppose a protected template from an old organisation remains in the
declared boundary, while a basal channel independently assembles a
complete new apparatus next to it. The original descendant set is
nonempty because it contains the template, and there need be no repair
event to which the parent condition applies. Removing that template leaves every channel of the new apparatus unchanged. Since the new apparatus has no descendant-supported witness, its assembly begins a separate lineage. The
old protected template may retain its own dormant lineage claim.

Support components are identified by their causal roles in work uptake,
repair, revision, or later endogenous reactivation, measured by
removing a component and comparing present or reachable reaction
propensities. This does not presuppose that the organisation is
living. The boundary between endogenous chemistry and external
rebuilding must still be physically specified. No theorem can recover
a unique individual from an unlabelled reaction list in a case of fusion
or arbitrary coarse graining.

\begin{prop}[Invariance under descriptive relabelling]\label{loc:core-physical-256}
\label{prop:physical-invariance}
Any bijective change of names for species, material states, and history
labels that preserves the process law, including reaction propensities,
work transactions, intervention effects and causal ancestry, preserves Definitions
\ref{def:physical-work}--\ref{def:physical-lineage}. In particular,
adding an alive or self label to a passive process changes none of
these predicates.
\end{prop}
\begin{proof}\label{loc:core-physical-265}
Each predicate is defined by a numerical transaction, a generator
difference under the same intervention, or an edge in the physical
reaction ancestry graph. An isomorphism preserving those objects
preserves each predicate. A bare new label alters no such object.
\end{proof}

\subsection{One criterion for renewable self-revising continuity}\label{ext:482}
\label{sec:v6-unified-life-criterion}

A finite stock of switches can support a single revision even if the system has no way to revise again. Conversely, an internal lossless reviser may support
indefinitely many funded changes without a positive restoration
transaction for that particular component. We therefore ask whether the system can revise repeatedly and replace whatever it consumes in the process.

Before classification, specify a system boundary \(B\) and material
lineage rule; a measurement scale \(\tau_0\) at which constraints
can be identified by the generator intervention of Definition~\ref{def:material-constraint}; a finite set \(Z\) of measured
environmental regimes, each reachable from the declared initial
regime \(z_0\) in the challenge graph; a directed challenge graph
\(G=(Z,E)\); and a recovery window \(T>0\). The challenge graph
lists changes for which the organisation is being assessed. The test covers only these challenges. The environment
remains in each new regime for at least \(T\) during a challenge.
For this certificate, the eligible active states in each regime
share a measured incumbent constraint mode \(c_z\) (or a class with
the same process generator). If several modes are observed, apply
the certificate to each candidate mode family separately.
Let \(E_{\rm rev}\subseteq E\) contain at least one edge on which
the incumbent \(c_z\) lacks the declared
work-uptake/repair route under the new regime.
Membership in \(E_{\rm rev}\) is determined by the measured reaction
generators, not by whether the system subsequently survives or a
successful replacement constraint is known.
Require that there be admissible finite words from \(z_0\) with arbitrarily many occurrences of edges of \(E_{\rm rev}\). Equivalently, a reachable directed cycle contains such an edge. A cycle can be repeated, and a long enough list of demands repeats a demand edge, giving the required cycle after removing any detours.

For each \(z\), predeclare a physical safe set \(S_z\) and an
\emph{eligible active region} \(\overline C_z\subseteq S_z\)
from work, indispensable-material, and lineage-failure measurements.
Every state in \(\overline C_z\) must have the measured uptake route when the store needs filling, the ordinary repair route for the declared damage and an internal revision route when an outgoing challenge in \(E_{\rm rev}\) arrives. A full undamaged device need not draw fuel or repair itself at that instant. A \emph{recovery core} \(C_z\subseteq\overline C_z\)
is a subset to which the system can repeatedly return. These margins and guards are specified from
the apparatus before testing renewable return. For each
indispensable component, predeclare at least one physically
sublethal diagnostic damage intervention, and let
\(\mathcal D_z(x)\subseteq S_z\) be the resulting perturbed states
from \(x\). They are selected by intervention size and physical
safety, without checking whether the system repairs them. Write
\(x\leadsto_z^T C_z\) if the system's own
positive-rate channels, using only imported fuel and passive feedstock
from the declared reservoirs, have a finite, ledger-paid,
same-lineage path that stays in \(S_z\) and reaches \(C_z\) within
\(T\). For a finite-rate, nonexplosive stochastic reaction process,
this means strictly positive probability, not certainty.

For an environmental edge \(z\to z'\), write
\(x\leadsto_{zz'}^T y\) when an internally enabled, finite,
ledger-paid, same-lineage path from \(x\in S_z\) to
\(y\in S_{z'}\) remains in the appropriate declared safe sets
during the change and completes within the recovery window. When
\((z,z')\in E_{\rm rev}\), the path must include a material
constraint revision verified by the generator intervention. A path
ending in a recovery core must leave the capacity for its next
outgoing revision available. Rebuilding by an external technician does not qualify as an internal path. A lossless reviser can remain available without a restoration reaction. If the path consumes or disables a reviser, the system must replace or reactivate it before returning to the core.
Decision states include all residual stocks, clocks and flags on which the next operation depends. The return certificate covers any necessary waiting period until the next decision. For random jumps use sets of admissible times of positive conditional probability. In the finite homogeneous jump model with no further timing guards, any prescribed finite string of enabled jumps has such a set in every positive window.

\begin{definition}[Renewable self-revising continuity for a specified scope]\label{loc:core-physical-341}
\label{def:v6-renewable-continuity}
The organisation at \(x_0\) has \emph{renewable self-revising
continuity} relative to \((B,\tau_0,G,T,\mathcal D)\) if there is
a family of nonempty recovery cores
\((C_z\subseteq\overline C_z)_{z\in Z}\)
containing \(x_0\in C_{z_0}\) such that:
\begin{enumerate}
\item the system's own measured channels take up usable work and
restore every declared perturbed indispensable component: for every
\(x\in C_z\) and \(d\in\mathcal D_z(x)\), the perturbed state
has a path \(d\leadsto_z^T C_z\);
\item for every allowed challenge \(z\to z'\) and every
\(x\in C_z\), there is a path
\(x\leadsto_{zz'}^T y\) for some \(y\in C_{z'}\);
\item at least one edge in \(E_{\rm rev}\) requires a change in a material constraint that the system executes and funds internally while maintaining the same supported lineage.
\end{enumerate}
For a protected dormant starting state \(d\) outside the eligible
active region, the criterion extends to that same material lineage
if and only if a separately declared favourable return event enables an
internal, descendant-supported, positive-rate restart path from
\(d\) to an active \(x_0\in C_{z_0}\). The active challenge graph
starts after that return. A dormant interval itself need not have
work uptake. This definition concerns the structural capacity to meet finite sequences of challenges. The system's stochastic lifetime
and probability of surviving indefinitely are separate quantities.
\end{definition}

\begin{prop}[Single use, replenishment and repeatability]\label{loc:core-physical-371}
\label{prop:v6-wording-gap}
One funded revision does not imply the capacity defined in Definition~\ref{def:v6-renewable-continuity}. Conversely, this capacity need not entail any restoration of a reviser component. In a finite-stock system, if each
required revision consumes at least \(r>0\) of a component with
initial stock \(U<\infty\) and no internal restoration, at most
\(\lfloor U/r\rfloor\) such revisions occur. If that challenge
can recur arbitrarily often in \(G\), no recovery-core family of
Definition~\ref{def:v6-renewable-continuity} exists. A lossless
internally enabled reviser with \(r=0\), sufficient replenishment of the work it expends, and ordinary repair can instead return
to the same core after every change without producing new reviser
material.
\end{prop}
\begin{proof}\label{loc:core-physical-386}
The finite-stock bound follows directly from the pathwise reviser
ledger \eqref{eq:physical-reviser-ledger}: after \(N\) changes the
stock is at most \(U-Nr\). If a supposed core recovered after each
of arbitrarily many repeated challenges, its revision guard would
remain enabled after \(\lfloor U/r\rfloor+1\) changes, contradicting nonnegative inventory.

Consider two alternating regimes $z=0,1$, an installed mode $c$ and one stored unit of work. When the store is empty, the sole uptake channel has rate one if $c=z$ and zero otherwise. Without a trigger both modes persist. At unit time the two clamps therefore give uptake probabilities $1-e^{-1}>1/4$ and zero. The internal mismatch signal triggers a positive-rate mode change costing the stored unit. Once the mode matches the regime, the store can refill. A retained on-board role remains active throughout. For each indispensable role let the sublethal test displace it slightly without reducing its active count. A positive-rate realignment also costs one unit and permits refill. Both paths have safe reserve readings $1,0,1$. In each regime the matched intact state with a full store is a core. The switch is lossless and has no restoration debit. If instead the switch consumes its sole switching element at the first change, the unchanged operating role can still draw fuel but the next change is impossible. Thus the modified device can revise successfully only once.

\end{proof}

\begin{prop}[Structural repeatability and stochastic mortality]\label{loc:core-physical-397}
\label{prop:v6-structural-vs-probability}
For every finite challenge word allowed by \(G\), Definition~\ref{def:v6-renewable-continuity} supplies a paid,
same-lineage, safe path that completes every required revision and
returns to a core. In a stochastic network with positive rates,
finite total exit rates, and no explosion, that finite path has
positive probability. If conditional completion
probabilities for the prescribed paths are bounded below by
\(p\in(0,1]\), the probability of completing the first \(n\)
challenges is at least \(p^n\). For \(0<p<1\) this bound alone
gives no positive lower bound on infinite survival. For \(p=1\),
if the premise holds on every prefix of the same infinite schedule,
all its challenges are completed almost surely.
\end{prop}
\begin{proof}\label{loc:core-physical-411}
Induct on the length of the challenge word. The first core path
ends in a core from which the next path is available. The work and
lineage conditions are part of every path, so the concatenated path remains fully funded and preserves the lineage throughout any intervening waiting period. For finite homogeneous rates one can assign successive jumps disjoint ordered open subintervals within the window. The exponential holding law gives a positive probability that each required jump occurs in its assigned interval and that no competing jump occurs during the remaining time. More general guards require the admissible time sets specified above. The chain rule gives the
product lower bound under the uniform bound \(p\).
For \(0<p<1\), independent trials with success probability \(p\)
attain the bound on every prefix and \(p^n\to0\). For \(p=1\)
each prefix succeeds almost surely. Their countable intersection
has probability one under the common law of the schedule.
\end{proof}

\begin{prop}[A finite-state test for renewable revision at a given scope]\label{loc:core-physical-420}
\label{prop:v6-life-fixed-point}
Suppose the guarded physical reaction graph and the declared
perturbation sets are finite and all channel rates are finite. Use the positive-rate channels to compute the
\(T\)-bounded paid reachability relation, assumed decidable for the
declared timing and funding guards. For a family
\(W=(W_z\subseteq\overline C_z)_{z\in Z}\), let
\[
 \mathcal F(W)_z=\left\{x\in\overline C_z:
 \begin{array}{l}
 \text{every state in }\mathcal D_z(x)
      \text{ has a paid return path to }W_z,\\
 \text{and for every }(z,z')\in E\text{ there is a paid path }
      x\leadsto_{zz'}^T y\in W_{z'}
 \end{array}\right\}.
\]
Start at \(W^{(0)}_z=\overline C_z\) and set \(W^{(n+1)}=\mathcal F(W^{(n)})\). After finitely many deletions, the iteration reaches the greatest fixed point \(W^*\). Subject to the
nontrivial revision-edge requirement above, an \emph{active} initial
state satisfies Definition~\ref{def:v6-renewable-continuity} exactly when
\(x_0\in W^*_{z_0}\). A protected dormant starting state has the
extended classification exactly when its independently specified
return event admits an internal, descendant-supported restart path
into \(W^*_{z_0}\).
\end{prop}
\begin{proof}\label{loc:core-physical-446}
The operator \(\mathcal F\) is monotone: enlarging targets cannot
destroy an existing path. Because \(\mathcal F(W^{(0)})\subseteq
W^{(0)}\), the iterates form a nonincreasing sequence by monotonicity. Since the state space is finite, they stabilise at a fixed point \(W^*\). Every
family of recovery cores satisfying Definition~\ref{def:v6-renewable-continuity} is a post-fixed family
\(C\subseteq\mathcal F(C)\). Induction gives
\(C\subseteq W^{(n)}\) for all \(n\), hence
\(C\subseteq W^*\). Conversely, the fixed-point identity provides
the required repair and challenge-return paths from every state in \(W^*\). If the initial state belongs to this family, following one admissible word to each reachable regime yields a member of that regime's core. All regimes are reachable, so no core is empty and every required demand has a source. The specified revision test applies to each such demand.

\end{proof}

The fixed-point calculation is standard in viability theory. The substantive
physical inputs are the intervention-tested constraint, endogenous
channel set, transaction ledger, lineage support, and declared
perturbations. A change of boundary, challenge family, or time scale
can change the classification. No criterion of this kind is invariant
under arbitrary coarse-graining.
For a homogeneous finite-rate continuous-time Markov chain with
no further timing guards, every feasible finite jump sequence has
positive probability of completion before every \(T>0\).
Thus \(T\) does not change this \emph{binary structural} predicate
in that subclass. The measured completion probability as a function of \(T\) characterises the speed and reliability of recovery.
An applied test can specify a minimum completion probability in advance. The structural test imposes no such threshold.

\begin{prop}[Dependence on the challenge graph]\label{loc:core-physical-476}
\label{prop:v6-scope-dependence}
Definition~\ref{def:v6-renewable-continuity} does not give a
scope-independent binary life predicate. There is a single physical
reaction system and initial organisation for which the definition
holds for one predeclared recurring challenge graph and fails for
another. Therefore the proposed universal identity between life and
renewable self-revision additionally requires an independently fixed
rule selecting admissible system boundaries, challenge graphs,
damage interventions, and scales, and a quantifier over those
admissible tests. That rule is not supplied by the fixed-point
calculation.
\end{prop}
\begin{proof}\label{loc:core-physical-489}
Use the lossless two-mode device of Proposition~\ref{prop:v6-wording-gap} and denote its regimes by \(z_0,z_1\). The alternating challenge graph
\(z_0\leftrightarrow z_1\) satisfies Definition~\ref{def:v6-renewable-continuity}. Add a third independently
measured regime \(z_2\) in which neither route nor any other
internally available reaction admits work uptake, and let the
declared graph contain the recurring challenge
\(z_0\leftrightarrow z_2\). Its eligible active region in
\(z_2\) is empty, so no recovery-core family exists. The physical
system and initial state are identical. Only the declared test
family differs. To infer living status, we would have to specify in advance which tests are admissible and whether the system must pass some or all of them.
\end{proof}

\subsection{Scope admissibility and the choice of a focal boundary}\label{ext:747}
\label{sec:v7-scope-atlas}

The physical ledgers and intervention tests determine what a
\emph{declared} system can do. They do not designate one focal
organisation or one ecological test from an unlabelled laboratory
process. A scope rule must therefore be specified independently of
the return paths whose existence Definition~\ref{def:v6-renewable-continuity} tests.

\begin{definition}[Predeclared scope record]\label{loc:core-physical-515}
\label{def:v7-scope-record}
A scope record \(\mathcal R\), fixed before safe return is measured, specifies the following.
\begin{enumerate}
\item a focal material seed, a system boundary \(B\), labelled
cross-boundary fuel, feedstock, waste, and repair ports, and an
ancestry rule, all fixed by material tracing and removal
interventions rather than by a later renewal verdict;
\item a partition of independently measured environmental
conditions into regimes \(Z\), an independent exposure record or
randomised challenge protocol, a threshold and observation window
for including its directed edges in \(G\), and the starting regime;
\item an intervention grid for each component whose removal
changes a measured present or reachable work-uptake, repair,
routing, or protected-restart channel.
The resulting diagnostic states \(\mathcal D_z(x)\) are admitted
by dose and absence of immediate dispersal, with the tracked
ancestral material still present, without first checking whether
they are repairable;
\item the intervention tolerance, measurement scale \(\tau_0\),
safe and eligible sets, and recovery window \(T\). The scale
is chosen from the independently measured interval on which
the putative constraint is stable while its constrained process
changes, as in Definition~\ref{def:material-constraint}.
The window is fixed by the challenge dwell protocol or
environmental dwell record, without optimising it for return.
\end{enumerate}
The record also states which comparable records, if any, are
quantified over in a proposed test of $H_{\rm L}$. The record is
\emph{admissible} only when the measurement and intervention
requirements above can be verified. If either the scale or a safe diagnostic dose cannot be identified, report the test as unresolved.
This registration makes a scoped claim reproducible. It does
not assert that the current axioms select a unique record.
\end{definition}

The next proposition shows why the unlabelled physical data alone need not select a unique boundary. One can still specify a focal seed, retain several candidate boundaries or adopt an independently justified ecological convention.

\begin{prop}[No canonical choice of focal boundary]\label{loc:core-physical-558}
\label{prop:v7-no-canonical-boundary}
Let a boundary selector take only an unlabelled reaction/transport
law, its initial physical state, calibrated work transactions,
generator interventions, and material ancestry as input.
Suppose it must (i) choose exactly
one connected, minimal material support for a measured local \emph{type} of channel witness for work uptake, repair or constraint, without
specifying one spatially tagged instance, whenever such a
support exists, and (ii) commute with every isomorphism preserving
those physical inputs. No such selector exists on the class of
open physical systems used here. Consequently these axioms alone
cannot supply a unique tuple for a single focal individual
\((B,\tau_0,G,T,\mathcal D)\) for $H_{\rm L}$.
\end{prop}
\begin{proof}\label{loc:core-physical-573}
Take one finite apparatus with a connected minimal material
support \(K\), a nonempty work ledger, and measured constraint,
uptake, and repair channels. Put two physically identical,
organisationally disconnected copies \(K_1,K_2\) in identical
initial states and the same declared reservoir conditions,
with no organisational reaction
or ancestry edge between them. The full physical law has an
automorphism \(\sigma\) swapping the copies while preserving
every input named in the proposition. Its only connected
minimal candidate supports are \(K_1\) and \(K_2\).
A selector satisfying (i) must return one of them. Since the
input is fixed by \(\sigma\), equivariance in (ii) requires its
output to be fixed by \(\sigma\). Neither candidate is.
Selecting their union violates the single connected minimal
support requirement. This contradiction proves the claim.
Choosing a focal seed or allowing a set of answers changes the selection rule. Even with a specified seed, the challenge graph need not be unique. Proposition~\ref{prop:v6-scope-dependence} shows that the same reaction system meets the criterion on one recurring graph and fails it on another.
\end{proof}

\subsection{Individuation by intervention}\label{ext:839}
\label{sec:o11-individuation}

Given measured channels and ports, we can identify the full set of candidate \emph{material supports} without first deciding which of them are alive. To the analysis of indecomposable closure and multiple minimal autocatalytic sets \citep{orgClosure,huson2024} we add measured interventions, a work record, kinetic tolerances and an explicit test of uniqueness.

Fix a finite set \(V\) of distinguishable material sites at a declared
resolution. Register passive fuel/feedstock reservoirs and waste ports
separately from on-board sites. Record every active external rebuilding
port as such. Let \(G\) be the undirected two-section of the measured
\emph{organisational} causal hypergraph: sites share an edge only when
they jointly take part in an intervention-tested internal operation,
production, retention, or restart channel. Common exposure to a reservoir
or an environmental signal alone gives no organisational edge. Choose a
candidate physical anchor \(s\in V\). It qualifies for the registered
assay below only if its selective removal changes the \emph{intact
system's marked operative or retained-restart profile} beyond the
declared measurement tolerance. The anchor identifies the local process under study without classifying it as living.

Register a finite family \(I_0,I_1,\ldots,I_r\) of physically
admissible diagnostic interventions, with \(I_0\) the unperturbed
baseline and the others including the relevant single-site tests.
For every \(S\subseteq V\) and \(k\), let \(Q^{S,k}\) be the
measured finite-state generator when sites in \(V\setminus S\) are
clamped absent and protocol \(I_k\) is applied, while the registered
passive ports and environment are held fixed. Any active external
support used in these interventions remains explicitly recorded as an
imported dependency. A diagnostic aimed at an already absent site has
no on-board action under that clamp. An unavailable or unidentifiable clamp yields no
certificate for that candidate \(S\).
Before testing a candidate boundary, choose a finite operative assay
\(\mathcal A=\bigl(\{(E_j,T_j,\theta_j,\varepsilon_{jk}):
1\le j\le m,0\le k\le r\},(\kappa_s)_{s\in V}\bigr)\).
Each \(E_j\) is a registered path event labelled by its mechanism. It specifies a first occurrence or an event recognisable by a finite automaton, such as a particular
work-debited operation or an endogenously executed restart from retained
material. The events include the relevant channel, ancestry, port, and
work marks of the \emph{intact} process. An endpoint such as ``some
product appeared'' alone is insufficient to identify its support.
The horizons \(T_j>0\), operation thresholds \(0<\theta_j\le1\),
baseline-preservation tolerances \(\varepsilon_{jk}\ge0\), and
candidate-anchor tolerances \(\kappa_s\ge0\) are fixed
without reference to a life verdict. The intact organisation must meet
the operation threshold for each registered event under \(I_0\).
Otherwise the assay provides no current focal witness. The marked events
admit a common finite product generator with event flags for each \((S,k)\).
The recorded profile includes the \emph{responses} to the diagnostic
interventions, allowing separately tested activators and inhibitors to
be distinguished even when their joint removal preserves one endpoint
rate. Write
\[
 p_{jk}(S)=\Pr_{Q^{S,k}}(E_j\text{ occurs by }T_j),\qquad
 \mathfrak W_s=\left\{S\subseteq V:\begin{array}{l}
 s\in S,\ G[S]\text{ connected},\ p_{j0}(S)\ge\theta_j\quad\forall j,\\
 |p_{jk}(S)-p_{jk}(V)|\le\varepsilon_{jk}\quad\forall j,k
 \end{array}\right\}.
 \tag{\thesection-I1}\label{eq:o11-support-family}
\]
The candidate anchor is validated only if its independently registered
effect score
\(D_s=\max_{j,k}|p_{jk}(V\setminus\{s\})-p_{jk}(V)|\)
exceeds its registered diagnostic tolerance \(\kappa_s\). A merely named
site with no such intervention effect is not an anchor for this assay.
Set \(\mathfrak I_s=\min_{\subseteq}\mathfrak W_s\), the family of
inclusion-minimal passing supports. If \(\mathfrak W_s=\varnothing\),
the assay has no certified support at that resolution. This does not establish that the system is nonliving. For an unseeded description, return the union of
\(\mathfrak I_s\) over all intervention-validated anchors, retaining
the anchor and assay with each result rather than selecting one member.

\begin{thm}[Finite physical individuation atlas and exact uniqueness test]\label{loc:core-physical-675}
\label{thm:o11-atlas}
Use the registered finite physical data above and restrict the survey to candidates with the required clamp data.
\begin{enumerate}
\item If \(\mathfrak W_s\ne\varnothing\), then \(\mathfrak I_s\) is a
nonempty antichain, and each passing support contains at least one
member of \(\mathfrak I_s\).
\item Every isomorphism preserving material interventions, passive and
active port roles, the work record, the organisational hypergraph, the
assay, and anchor tolerances \(\kappa_{\sigma(s)}=\kappa_s\) maps
\(\mathfrak I_s\) bijectively to
\(\mathfrak I_{\sigma(s)}\). Thus every reported anchored support of one of two symmetric disconnected apparatuses is accompanied by its image in the other.

\item If \(\mathfrak W_s\ne\varnothing\), put
\(C_s=\bigcap_{S\in\mathfrak W_s}S\). A unique minimal
support exists if and only if \(C_s\in\mathfrak W_s\). Then
\(\mathfrak I_s=\{C_s\}\). Equivalently, every pair of passing supports
contains a passing support in its intersection.
\end{enumerate}
No conclusion here identifies a passing support with an organism.
\end{thm}
\begin{proof}\label{loc:core-physical-696}
Starting from any \(S\in\mathfrak W_s\), choose a passing subset of
\(S\) of smallest cardinality. It is inclusion-minimal even when
passing is nonmonotone under clamping. Distinct minimal members
cannot contain one another, proving the first clause. A physical
isomorphism carries each clamped generator, event probability, and
organisational edge to its counterpart, so it preserves membership in
\(\mathfrak W_s\) and the inclusion order. It therefore carries exactly
its minimal members to the minimal members for \(\sigma(s)\).

If there is a unique minimal member, call it \(M\). The first clause puts a minimal
member inside every \(S\in\mathfrak W_s\), hence \(M\subseteq S\) for
all \(S\). Because \(M\) itself passes, \(C_s=M\). Conversely, if
\(C_s\) passes, it is contained in every passing support and is the
unique minimum. This also proves the equivalent pairwise condition in
the finite family: a unique minimum lies in every pairwise intersection.
If every pair contains a passing subset, two distinct minimal members
would contain a third passing subset and could not both be minimal.
\end{proof}

Redundant construction pathways give a concrete nonunique case. Let
\(V=\{s,a,b\}\), with organisational edges \(sa,sb\). Suppose the
same marked, work-debited operation at \(s\) has rate \(1/100\)
whenever at least one of \(a,b\) is present, and rate zero otherwise.
Assume the sites are retained and no competing channel changes this
hazard before \(T=1\). The rate saturates, so the intact system and either single-catalyst
support have operation probability \(p=1-e^{-1/100}\) by \(T=1\).
Register \(\theta=\kappa_s=1/200\) and tolerance \(\varepsilon_{jk}=1/50\)
for the baseline and single-site tests. Removing the sole catalyst
from a single-catalyst support changes its probability by \(p<1/50\),
so both supports pass the registered response tolerances, while
\(\{s\}\) fails the operation threshold. Thus
\(\mathfrak I_s=\{\{s,a\},\{s,b\}\}\). If the tolerance is tightened
below \(p\), the diagnostic removal tests exclude both single-catalyst
supports and the connected full set is the unique minimum. The example
shows that an ambiguous boundary can be a measured resolution limit.
It does not presume that the apparatus is alive.

Preserving the baseline helps prevent a spurious identification of the individual. Suppose
\(b\) inhibits an \(s+a\) production channel in the intact system,
while \(s+c\) actually supplies the product. Removing \(b,c\) could
activate the previously unused \(s+a\) route, making \(\{s,a\}\)
pass an endpoint-only ``product made'' assay. A registered event marking
the \(s+c\) channel instead has positive intact probability and zero
probability under that clamp, so \(\{s,a\}\) fails whenever its
predeclared tolerance is smaller than the measured difference. The
atlas therefore reports fidelity only at its registered causal and
kinetic resolution. An overly coarse assay remains an explicit source
of ambiguity.

\begin{prop}[Finite-horizon stability under kinetic error]\label{loc:core-physical-746}
\label{prop:o11-stability}
Suppose the organisational graph, intervention family, and assay are
held fixed and each event is represented by a finite-state flagged
generator. Let a second measured model have, for every \((S,k)\), the
same initial state and flagged generator \(\widetilde Q^{S,k}\) with
\(\|Q^{S,k}-\widetilde Q^{S,k}\|_\infty\le\delta\), where the norm is the
maximum absolute row sum. Then
\[
 |p_{jk}(S)-\widetilde p_{jk}(S)|\le T_j\delta.
 \tag{\thesection-I2}\label{eq:o11-stability}
\]
For strictly positive baseline tolerances, put
\[
\gamma=\min\left\{
 \min_{S\subseteq V,j}|p_{j0}(S)-\theta_j|,\
 \min_{S\subseteq V,j,k}\left|\,|p_{jk}(S)-p_{jk}(V)|
                          -\varepsilon_{jk}\,\right|\right\}.
\]
If \(\gamma>0\) and \(2\delta\max_jT_j<\gamma\), the
passing-support family and its \emph{fixed-anchor} minimal atlas are
unchanged. If in addition every candidate anchor has
\(\lvert D_s-\kappa_s\rvert>2\delta\max_jT_j\), the set of
validated anchors and the unseeded union atlas are unchanged too. The claim
does not cover a graph edge whose organisational status itself changes
or a probability exactly on an assay or baseline-tolerance threshold.
\end{prop}
\begin{proof}\label{loc:core-physical-773}
For each flagged finite-state chain, Duhamel's identity gives
\[
 e^{TQ}-e^{T\widetilde Q}
 =\int_0^T e^{(T-t)Q}(Q-\widetilde Q)e^{t\widetilde Q}\,dt.
\]
Both Markov semigroups are contractions in the maximum-row-sum norm,
so the difference has norm at most \(T\delta\). Multiplying by the
common initial distribution and the event-flag indicator yields
\eqref{eq:o11-stability}. Both \(p_{jk}(S)\) and its intact baseline
\(p_{jk}(V)\) change by at most \(T_j\delta\), so their absolute
difference changes by at most \(2T_j\delta\). The strict gap prevents
any of the finitely many operation or baseline-preservation comparisons
from changing sign. Connectivity is fixed,
so \(\mathfrak W_s\) and hence \(\mathfrak I_s\) are unchanged.
The maximum defining each \(D_s\) is Lipschitz in the componentwise
response differences, so its value changes by at most
\(2\delta\max_jT_j\). The extra anchor margin preserves every
qualification decision and therefore the unseeded union.
\end{proof}

Positive rates alone provide no such stability. A reaction
enabled at rate \(\eta>0\) has positive finite-horizon completion
probability for every \(\eta>0\), while the zero-rate system has none,
even as \(\eta\downarrow0\). The kinetic gap in Proposition~\ref{prop:o11-stability} is therefore a substantive measurement
condition, not a result of structural reachability alone.

For a compact metric space of material sites, suppose the family of nonempty compact connected passing supports containing a given anchor is nonempty and closed in the Hausdorff hyperspace of nonempty compact sets. A nonempty descending chain has a nonempty compact intersection $D$. For any $\epsilon>0$ some member lies in the $\epsilon$-neighbourhood of $D$. Otherwise the closed portions at distance at least $\epsilon$ from $D$ have the finite intersection property and meet $D$, an impossibility. Thus $D$ lies in the closed family. Applying Zorn's lemma below each passing support gives a minimal one. The pairwise-intersection condition in Theorem~\ref{thm:o11-atlas} again characterises uniqueness. Closedness can fail. The admissible intervals \([0,t]\), \(t>0\), in \([0,1]\)
have no minimal member when the limiting singleton \(\{0\}\) fails the
assay. The finite theorem therefore needs an additional hypothesis in this continuum setting.

For a given assay, the atlas lists every minimal support. It also tells us when the support is unique and when errors in the rates leave the list unchanged. We still need to decide which roles constitute the individual, at what scale to treat a composite and how to trace its identity over time.

\subsection{The roles that constitute a support}\label{ext:1063}
\label{sec:o12-constitution}

Physical location alone cannot identify a \emph{constitutive} role. A replacement supplied by a technician and one made by the organisation can restore the same behaviour despite their different material origins. The ability to replace every component is also too strong a requirement. A terminally damaged organisation can lose that ability while it continues to operate. The following assay therefore keeps current
operation, retained restart or recovery, and future replacement distinct. This distinction builds on work on closure of constraints and chemical self-maintenance \citep{orgClosure,orgCOT}. A feedback graph alone does not establish that the system is an organism.

For every independently declared connected physical candidate boundary
\(U\subseteq V\) containing \(s\), including nonminimal boundaries
that retain quiescent templates or repair machinery, register a finite
inventory of material coordinates \(C_i\).
Check their constraint roles at the declared scale by Definition~\ref{def:material-constraint}. Build a \emph{raw provenance graph} on
all traced material components and reaction events before classifying any component as organisational. Its edges represent observed retention and production. Record the physically
marked reaction and transport channels, joint reactant/catalyst guards,
products, work/fuel/waste transactions, and active external ports.
The provenance of \emph{on-board} material may reflect inheritance from a parent that produced it or later implantation. A presently supplied
host enzyme or technician performing an active operation across the
boundary is a current external dependency. The records of origin and current dependence must remain distinct.

At an assessment time \(t\), keep three different observations:
\(H_t\), the marked events that actually occurred in this candidate's
history; \(a_e(x_t)\), the presently enabled channel propensities in
its actual material state; and \(q_e(T)\), the counterfactual
finite-window probabilities under registered favourable or damage
protocols. A possible future event does not belong in \(H_t\).
Register a \emph{continuity assay} before any life classification: its targets comprise one or more of the following physical events. These include mechanism-marked work-supported operation, production or retention of on-board material constraints, and an endogenous restart or return to operation through repair from physically retained
material. These are specified physical events rather than a verdict
of being alive. Register separate target sets for active and retained or recovering modes. The observed physical mode determines the applicable nonempty set
\(J_t\). For each target \(\ell\in J_t\) and diagnostic intervention
\(I_k\), let \(b_{\ell k}(A)\) be its measured finite-window
probability under the matched clamp to \(A\subseteq V\). The intact
baseline is always \(b_{\ell k}(V)\), with the registered favourable
protocol applied to the intact retained material for inactive targets.
Fix positive
operative detection thresholds \(\vartheta_\ell\) and
baseline-fidelity tolerances \(\zeta_{\ell k}\) beforehand. These are
measurement settings, not proposed life thresholds. Require
\(b_{\ell0}(V)\ge\vartheta_\ell\) for every applicable target before
any support can be certified. Otherwise this assay has no intact
continuity witness. Denote this joint condition by
\(\mathsf{Intact}_t\). Let
\(\mathsf{Res}_t(A)\) mean that each site of \(A\) is physically
present or retained at \(t\) with raw provenance traced in \(H_t\).
Let \(\mathsf{Eng}_t(A)\) mean that the registered active target has a
material channel presently enabled in the \emph{intact actual state}
and supported through \(A\), or, in the observed inactive/recovering
mode, that retained material in \(A\) supplies the registered paid
restart or repair-to-operation path. For this inactive case, the
retained material must already carry an intervention-certified
joint enabling relation at \(t\): disabling it reduces the return
probability under the matched protocol. A path whose first step is
independent assembly of all enabling constraints from passive
precursors is \emph{formation}, not restart. Both predicates are measured from physical
state, marks, and guards. Define
\[
\begin{split}
\mathfrak V_t(U)=\{A\subseteq U:\;&s\in A,\ \mathsf{Intact}_t,\
 \mathsf{Res}_t(A),\
 G[A]\text{ connected},\ \mathsf{Eng}_t(A),\\
& b_{\ell0}(A)\ge\vartheta_\ell\quad(\ell\in J_t),\quad
 |b_{\ell k}(A)-b_{\ell k}(V)|\le\zeta_{\ell k}
 \quad(\ell\in J_t,\ k=0,\ldots,r)\},\\
\mathfrak C(U)&=\min_{\subseteq}\mathfrak V_t(U).
\end{split}
\tag{\thesection-C0}\label{eq:o12-constitutive-support}
\]
For a dormant or temporarily disabled candidate, the witness is
retained material with a tested restart or repair-to-operation path
under the registered favourable or recovery environment.
Every witness records its work debit and any active external
dependency. If \(\mathfrak V_t(U)=\varnothing\), no support is
certified by this assay. This outcome does not establish that the candidate is nonliving. The
\emph{possible constitutive material} is
\(C^\cup(U)=\bigcup_{A\in\mathfrak C(U)}A\), and the material
required across all alternatives is
\(C^\cap(U)=\bigcap_{A\in\mathfrak C(U)}A\), when
\(\mathfrak C(U)\ne\varnothing\). A merely adjacent or causally
correlated site is excluded if it lies on no minimal continuity
witness. Redundant participants can lie in \(C^\cup\) without lying
in \(C^\cap\). These are assay-relative membership rules, not a
universal declaration that every member is biologically alive.

Define the \emph{typed constitutive-role profile} of \(U\) as
\(\mathscr C(U)=(\mathfrak C(U),\mathscr O_U,\mathscr D_U,
\mathscr P_U,\mathscr X_U,\mathscr H_U)\): \(\mathscr O_U\) records
observed and currently enabled operation on the minimal continuity
supports; \(\mathscr D_U\) records retained material and tested
restart and current recovery paths; \(\mathscr P_U\) records future internal replacement
paths after specified damage; \(\mathscr X_U\) records present active
external reliance; and \(\mathscr H_U\) records raw material origins
and past events. Each relation retains its rate, finite-window
probability, failure event, time, and work debit where applicable.
The full profile comprises these records for all registered connected candidate boundaries \(U\subseteq V\), together with the separately computed atlas of minimal operative supports used for individuation. Its tests need not coincide with present engagement or residence. A current material constituent may lack a future replacement route. Dormant or temporarily disabled material may contribute to reactivation even while it remains inactive. Renewal is a separate capacity and imposes no further pointwise condition on constitution.

\begin{prop}[Identification of the finite marked role profile]\label{loc:core-physical-932}
\label{prop:o12-identification}
For each clamp, assume a finite time-homogeneous nonexplosive jump process on the full relevant state with distinguishable
physical channel marks, independently recorded material effects, work
transactions, raw ancestry, and port roles distinguishing passive feedstock from active imports. Require the observed history \(H_t\), actual state
\(x_t\), and admissible interventions under which each claimed channel's source state has positive probability and which test the relevant \emph{joint} combinations of material guards. Then the marked path laws and those
physical records determine \(\mathscr C(U)\) at the registered
resolution on those reachable states, including the distinction between
internal replacement and active import. The determination is equivariant
under physical relabelling. If \(\mathfrak V_t(U)\ne\varnothing\),
its minimal family \(\mathfrak C(U)\) is a nonempty antichain and its
possible and required material sets are determined. If marks,
provenance, port roles, or
required interventions are unavailable, no such identification is
asserted.
\end{prop}
\begin{proof}\label{loc:core-physical-951}
For a channel \(e\) enabled at a reachable state \(x\), under any
registered intervention \(I\), its marked propensity is the observable
short-time derivative
\[
 a_e^I(x)=\lim_{h\downarrow0}h^{-1}
 \Pr_x^I(e\text{ fires during }[0,h]).
 \tag{\thesection-C1}\label{eq:o12-identification}
\]
Condition on the source state, which has positive probability, and append an initially clear flag $f$ set by $e$. Even when $e$ leaves the other coordinates unchanged, the augmented generator satisfies $Qf(x,0)=a_e^I(x)$. The first-order expansion of $e^{hQ}f$ gives the limit. The same
calculation under each admissible joint clamp identifies which measured
material guards change that propensity. The channel's independently
recorded stoichiometry, work transaction, raw ancestry, and port mark
distinguish production/retention by internal parents from an active
external operation. Finite marked path laws determine which compatible
channel sequences are reachable and their finite-window probabilities.
The observed \(H_t\) and \(x_t\) distinguish realised history and
presently enabled channels from that counterfactual reachability.
Enumerating the finitely many candidate supports and applying the
predeclared response comparisons gives \(\mathfrak C(U)\) and its
union and intersection. When one candidate passes, a passing subset
of least cardinality exists. Distinct minimal supports cannot contain
one another. A relabelling preserving those physical records
maps the same derivatives and paths to their relabelled counterparts.
Without distinguishable marks or a feasible guard intervention, two
mechanisms can have the same observed path law, so the final limitation
is necessary.
\end{proof}

The structural test for production and retention is exact and separate from the test for current constitutive roles. For a registered damage protocol on \(i\in U\),
write \(P\to i\), with \(P\ne\varnothing\), when a measured internal, work-paid replacement path
restores \(i\)'s physical constraint role from the available on-board
parent set \(P\subseteq U\), with passive inputs allowed and no active
external builder. For a registered damage-free hold, write
\(P\Rightarrow i\) when retention of \(i\)'s material role through
the declared interval requires the available on-board set \(P\).
\(P=\varnothing\) is admitted only for genuinely passive retention.
Any active external maintainer is recorded in \(\mathscr X_U\), not
silently treated as an internal parent. Both kinds of edge retain their
separate measured probability and work record. Parent sets record
joint requirements, so these are directed \emph{hypergraphs}. Related methods iteratively remove unsupported catalytic roles
\citep{citeRaf}. Put
\[
 F_U(X)=\{i\in X:\exists\,P\subseteq X\text{ with }
       (P\Rightarrow i\ \text{or}\ P\to i)\},
 \qquad X_0=U,\quad X_{n+1}=F_U(X_n).
 \tag{\thesection-C2}\label{eq:o12-producer-kernel}
\]

\begin{thm}[Greatest set admitting structural retention or production]\label{loc:core-physical-1002}
\label{thm:o12-producer-kernel}
The iteration in \eqref{eq:o12-producer-kernel} stabilises after at
most \(|U|\) strict deletions at a unique greatest fixed point
\(X_U^*\). Every subset of \(U\) whose members each have a registered
retention or replacement hyperedge with all parents in that subset is
contained in \(X_U^*\). If no member of \(X_U^*\) has an
empty-parent retention edge, every nonempty \(X_U^*\) contains a
directed dependency cycle. These structural claims concern individual paths. They do not establish joint or repeated restoration, reliable renewal,
or living status.
\end{thm}
\begin{proof}\label{loc:core-physical-1014}
The map \(F_U\) is monotone and deflationary: \(X\subseteq Y\)
implies \(F_U(X)\subseteq F_U(Y)\), and \(F_U(X)\subseteq X\).
Its iteration from finite \(U\) descends until a fixed point, with
at most \(|U|\) strict deletions. If \(Y\subseteq U\) has the
stated hyperedge property, then \(F_U(Y)=Y\). Inductively
\(Y\subseteq X_n\) for every \(n\), hence \(Y\subseteq X_U^*\).
If there is no empty-parent retention edge, choose one parent from a
nonempty witnessing parent set for each \(i\in X_U^*\). Following these parent links in the
finite set repeats a vertex and gives a directed cycle.
\end{proof}

The producer kernel is a capacity record, not the current constituent
set. The same operative support can have an internal \(\{s\}\to a\)
replacement edge in one apparatus and a finished \(a\) delivered
through an active external port in another. Removing an edge can only shrink \(K=X_U^*\), since each family still passing the test passed it before deletion. Equality holds precisely when every member of \(K\) retains a witness with all parents in \(K\). Indeed, that condition keeps \(K\) itself admissible. If \(s\) and \(a\) both admit retention, deleting \(\{s\}\to a\) leaves both. If the edge was the sole witness for \(a\), that role drops out of the kernel even while present operation \(\mathscr O_U\) continues. Lost future repair alone does not determine present constitution.

To see why kinetics matter, let repair and irreversible failure have independent exponential clocks of constant rates \(\eta>0\) and \(f>0\) with no other exit. Integrating the repair density against failure survival up to a finite time \(T>0\) gives

\[
 q_T(\eta,f)=\frac{\eta}{\eta+f}
             \bigl(1-e^{-(\eta+f)T}\bigr)
 \longrightarrow0\qquad(\eta\downarrow0).
 \tag{\thesection-C3}\label{eq:o12-failure-race}
\]
The replacement hyperedge and structural fixed point are unchanged
for all \(\eta>0\), even as the probability of recovery tends to zero. Accordingly, each edge of \(\mathscr P_U\) retains a measured
recovery profile under a predeclared damage protocol, failure event,
and horizon, not just a possible path.

There is an additional exact test of infeasibility for the independently calibrated stationary replacement problem. Let
\(d\in\mathbb R_+^n\) be the measured demand to replace degrading constitutive
material; let \(A\in\mathbb R^{n\times q}\) give net production of
that material by \emph{endogenous} channels; and let
\(\mathcal F\subseteq\mathbb R_+^q\) be a nonempty compact convex
set of jointly admissible mean fluxes, already incorporating measured
kinetic caps, catalyst guards, and work limits. Active import of
finished constraints is excluded from \(A\) and recorded in
\(\mathscr X_U\). The stationary flux model does not assume that any given trajectory reaches a steady state.

\begin{thm}[Dual certificate for a replacement deficit]\label{loc:core-physical-1057}
\label{thm:o12-flux-dual}
There exists \(v\in\mathcal F\) with \(Av\ge d\) componentwise if
and only if
\[
  y^\top d\le\sup_{v\in\mathcal F}y^\top Av
  \qquad\text{for every }y\in\mathbb R_+^n.
  \tag{\thesection-C4}\label{eq:o12-flux-dual}
\]
When \(\mathcal F=[0,u]\), the right side is
\(\sum_{j=1}^q u_j[(A^\top y)_j]_+\). A nonnegative \(y\) that
violates \eqref{eq:o12-flux-dual} quantifies the infeasibility of that measured replacement budget.
\end{thm}
\begin{proof}\label{loc:core-physical-1071}
If \(Av\ge d\), multiplying by \(y\ge0\) proves every inequality.
Conversely, let
\(K=A\mathcal F-\mathbb R_+^n\). It is nonempty, convex,
downward closed, and closed because \(A\mathcal F\) is compact.
If no feasible \(v\) exists, then \(d\notin K\). Strict separation
of the point \(d\) from \(K\) yields a vector \(y\) with
\(y^\top d>\sup_{z\in K}y^\top z\). The supremum is finite only
if \(y\ge0\), because \(K\) is downward closed in every coordinate.
For such \(y\), \(\sup_{z\in K}y^\top z=
\sup_{v\in\mathcal F}y^\top Av\), contradicting
\eqref{eq:o12-flux-dual}. For a box of independent channel caps,
maximising each coefficient separately gives the displayed sum.
\end{proof}

This bounded replacement test is one kinetic refinement of structural
flux closure. Related refinements of feasibility conditions appear in
\citet{peter2010}. It remains conditional on the calibrated
\(A,d,\mathcal F\).
A feasible mean flux alone establishes neither pathwise maintenance nor a stable fixed point. Proposition~\ref{prop:o12-identification} and the measured recovery profiles distinguish these questions from the identification of material roles. Whether the resulting profile characterises \emph{all and only} natural living individuals remains a separate question.

For a protocell, the assay identifies which measured membrane, catalyst and work channels enter its current minimal supports. Whether it can later replace them is a separate \(\mathscr P_U\) measurement. For a dormant spore, the assay uses the retained-restart target. The spore may have no current \(\mathscr O_U\).
For a temporarily disabled cell, the target is a funded return to operation through repair based on retained material. Such a cell need not be classified as dormant.
A sterile or terminally damaged organism can still have a current
continuity witness when reproduction or future repair is absent.
A virion and an infected cell require separate declared boundaries:
proteins already packaged in a virion have recorded host origin but are
on board, while host activity constructing new virions is a present
active external dependency at the isolated-virion boundary. The
infected-cell composite has its own typed profile. A catalytic network
or flame must meet the same physical constraints and continuity
assay, and may thereby challenge the sufficiency of a proposed life
identity. An artificial self-repairing machine receives the same
test. No outcomes for those physical systems are inferred from the
finite theorems alone.

\subsection{Identity under successive replacements}\label{ext:1372}
\label{sec:o13-continuity}

Philosophical accounts distinguish organisational continuity through material and functional turnover from numerical identity at reproduction
\citep{difrisco2020,griesemer2014}. We give a physical test of continuity and specify when it fails. Definition~\ref{def:physical-lineage} is a strict fully autogenous certificate.
Requiring every organisational parent to descend from the source
can end the strict certificate when a graft becomes indispensable,
even if the recipient maintains an operative role throughout. Conversely, ancestry from one old catalyst to
a new product is not enough to call the product the same individual.

Fix \emph{one realised physical history}, not a pool of mutually
exclusive trial histories. Register finitely many marked event times
\(t_0<t_1<\cdots<t_N\), including each measured incorporation,
temporary shutdown/recovery, physical segregation, merger, and every
first loss or re-establishment of a role support. For a finite
nonexplosive jump process, all relevant state jumps on the observed
finite interval can be marked. A continuous segment between marks
requires a separate pathwise or invariant-set certificate that an
active or retained/recovering witness persists throughout that whole
segment. If the record cannot resolve an unmarked gap, continuity
across it is uncertified.
At time \(t_k\), let \(\mathcal U_k\) be the registered finite family
of connected physical candidate boundaries. For each \(U\in\mathcal U_k\),
let \(\mathfrak C_k(U)\) be the family of minimal witnesses for active,
retained or recovering roles within \(U\). Alternative witnesses
within that boundary represent different mechanisms of a single
candidate. Two boundaries
count as \emph{separately established} at an event only if their
material supports can be separately traced and independently assayed
for nonempty constitutive-witness families under matched ports. This
is a declared physical multiplicity test, not an identity label. A
mother cell and a sufficiently matured, independently testable
forespore can thus be assessed as two supports before mother-cell
lysis. Parent-to-spore ancestry alone does not establish that they are the same individual.
If one proposed broad boundary contains separately established
sub-boundaries, retain both the broad and local profiles in the atlas.
Do not treat all their alternative supports as one focal individual's
initial roles without a separately declared composite-individual claim.

Make a time-expanded graph whose vertices are the whole physical
profiles \(v=(k,U,\mathfrak C_k(U))\), one vertex for each candidate
boundary at each marked time. Let
\(\operatorname{Role}(v)\) comprise the required roles on its minimal
current or retained/recovering witnesses, together with resident
backup roles in \(\mathscr D_U\) or \(\mathscr P_U\) only when a
predeclared intervention disabling the focal support \emph{reduces}
the backup's retention or its ability to sustain the registered focal
continuity target beyond diagnostic tolerance in the intact baseline,
and the backup does not pass the separately established
boundary test. Storage of a spare within a broad \(U\), potential future usefulness and active operations at external ports do not suffice.

A relay \(e:v\to v'\) records an \emph{actual}, jointly executable
chain of typed physical role transfers between successive times. Its
permitted transfer hyperedges are: (i) retention of an enabling
material role; (ii) work-debited internal production of a new
enabling constraint from jointly required on-board parents; and
(iii) incumbent-supported incorporation of an imported part into a
new joint enabling relation. For (iii), a predeclared matched
intervention on the incumbent role, holding the passive environment and
the imported part fixed, must change the \emph{formation or retention}
of that joint constraint beyond diagnostic tolerance. A bare start
signal to an already complete external machine, passive feedstock,
shared location, and a catalyst making an unrelated output carry no
constitutive role-transfer edge. All actual joint guards, work, ports,
and raw provenance remain attached. The incumbent's source role must
contribute to a later baseline-faithful operative or retained/recovery
witness. Coalitional interventions resolve redundant parents. A
temporary stop in active flux is allowed only if a retained/recovering
role witness covers the entire inactive interval. Each relay certifies uninterrupted support throughout the interval, including both endpoints. Unresolved event, intervention, or interval provenance gives
no certificate.

For a subset \(C\subseteq\operatorname{Role}(v)\), define
\(\Phi_e(C)\) to be the set of roles of \(v'\) that lie on its
baseline-faithful minimal witnesses or integrated backup layer and
are reachable from \(C\) through the actual permitted transfer
hyperedges of \(e\). Starting from \(C\), process each occurrence once in causal order. Colour an output if its full joint guard holds and a required, intervention-verified parent is already coloured. Simultaneous outputs use the pre-event colours unless the record establishes a physical order. At each cut use only colours reached by that prefix and still supported at the cut. At the endpoint intersect with \(\operatorname{Role}(v')\). Set
\(\Phi_e(C)=\varnothing\) unless, at every instant of the
\emph{whole} relay interval, some \(C\)-descended required role or
joint enabling relation is covered by an operative or
retained/recovering witness. The particular role may change at an
actual supported handoff. Generic uncoloured support elsewhere in \(U\) does
not bridge a gap in the source-rooted claim.
The material of an imported graft need not descend from the source. Its new \emph{joint enabling relation} can acquire a source
role through verified host-supported incorporation. A merely
co-located remnant cannot colour the new mechanism. Choose a source
\emph{profile} \(r\) at \(t_0\) with a nonempty constitutive witness family, and colour all its integrated roles,
including already present redundant backup mechanisms. Keep a family
of coloured role sets, rather than only a yes/no boundary label:
\[
\begin{split}
\mathcal R_0(r)&=\{\operatorname{Role}(r)\},\\
\mathcal R_{k+1}(v')
 &=\{\Phi_e(C):v\in\mathcal V_k,\ e:v\to v',\
       C\in\mathcal R_k(v),\ \Phi_e(C)\ne\varnothing\}.
\end{split}
\tag{\thesection-ID1}\label{eq:o13-root-recurrence}
\]
Here \(\mathcal V_k\) is the profile-vertex set at time \(t_k\).
An empty family has no rooted relay. This colouring is necessary
because an uncoloured local chain can be falsely transitive: a source
scaffold \(s\) helps a composite \(\{s,x\}\), after which an
imported \(x\) alone supports a new apparatus. The two local links
do not make the final \(x\)-only organisation a continuation of
\(s\).

\begin{thm}[Finite rooted-continuity and separation certificate]\label{loc:core-physical-1233}
\label{thm:o13-rooted-relay}
Consider the finite record of one realised history specified above, with all supports recorded. Suppose the finite set of certified relay edges and transfer maps is given explicitly or is effectively computable from convergent error bounds and strict comparison margins. If
\(\mathcal R_0(v)=\varnothing\) for \(v\ne r\),
the recurrence \eqref{eq:o13-root-recurrence} returns exactly the profile vertices
reachable by an uninterrupted chain of source-coloured constitutive
relays. The result is decidable and equivariant under any isomorphism
preserving interventions, marks, ports, work, and raw provenance. A
source-coloured vertex can remain reachable after complete turnover
of the source's original atoms or a retained/recovering interval.
If every path to a proposed terminal witness crosses a time cut or
continuous subinterval with no source-coloured retained, recovering,
or operative role, the source has no
certified continuity to it. This excludes certification at the registered resolution but does not establish biological death.
\end{thm}
\begin{proof}\label{loc:core-physical-1251}
At \(t_0\), precisely the integrated roles of the source profile are
coloured.
Within a relay, induction on the event list gives the exact forward trace. A colour is retained or comes from an actual output with a verified coloured parent, and every such eligible step is included at that event.
Assume the recurrence lists exactly the colour sets attained by witness histories at
\(t_k\). Every set it adds at \(t_{k+1}\) is the image of one such
history through one actually marked, intervention-certified relay,
so it has a continuous source-supported history. Conversely, the last
edge of any qualifying history at \(t_{k+1}\) has a qualifying
predecessor history at \(t_k\), whose colour set is listed by induction, so the
recurrence adds its role image. Finiteness gives termination and
decidability. Physical relabelling maps every vertex, typed event,
intervention result, and role image to its counterpart, proving
equivariance. Repeated local production can replace all original
atoms while transferring the coloured organisational role at each
event. A retained/recovering witness supplies a vertex during inactive
intervals. Discard a relay that fails its interval test. Under the stated obstruction, each proposed chain fails at some time cut, so none reaches the terminal witness. Other branches can survive.

For example, consider two histories arriving at a common profile with separate colours \(\{a\}\) and \(\{b\}\). If the next interval needs \(a\) at its first cut and \(b\) at the second, with no transfer between them, both histories fail. Pooling colours would falsely accept the interval. Conversely, a certified \(0\to1\to2\) relay can preserve continuity with only role \(2\) present at the end.

\end{proof}

The theorem certifies rooted organisational continuity, which can
branch. It does \emph{not} equate every descendant with the same
numerical individual. Define a \emph{single-process track} on a
recorded interval where the chosen focal boundary remains supported
through each relay and does not itself become a separately established
daughter or lose its support into a new composite. The parent can
retain such a track while producing a distinct bud. An imported graft
can be asymmetrically incorporated when the recipient's own support
persists across installation and the graft alone cannot realise the
recipient's registered target. One ongoing focal boundary with at least one
source-coloured role relay gives a conditional persistence
certificate under the stated process-continuity convention. If a
daughter is separately established while the parent remains active,
the link to the daughter is a generative ancestry edge, even if the
parent later dies and the daughter is the only surviving descendant.
At a fission or fusion mark, report all rooted lineages and the event's
physical asymmetry. A claim of continuing identity needs a separately
certified focal track and cannot follow merely from endpoint degree
one.
Even without temporal overlap, a parent could assemble a new autonomous
support that becomes operative at the instant the old one ceases.
Rooted ancestry and the number of endpoint supports then cannot by
themselves distinguish reproduction from continuity. Unless the
registered event record independently certifies that one focal
boundary process was carried through that instant, the numerical
identity result is \emph{undetermined}, not a forced continuation.
The same terminal view can also arise with or without a separate branch at an intermediate time. Without a physical track the remaining observations admit both assignments of identity.

\begin{prop}[Symmetric fission has no unique invariant heir]\label{loc:core-physical-1304}
\label{prop:o13-fission}
Suppose one source organisation undergoes a registered fission into
two separately supported, physically isomorphic daughters, and an
automorphism of the complete recorded physical data fixes the source
while exchanging the daughters. No equivariant rule using only those
data can select exactly one daughter as numerically identical to the
source.
\end{prop}
\begin{proof}\label{loc:core-physical-1313}
The automorphism fixes the input and exchanges the two possible
single-daughter outputs. Equivariance would require the selected
output to be fixed, but neither daughter is. Selecting both would violate uniqueness. Thus an asymmetry or an
explicit extra identity convention is necessary.
\end{proof}

The relay test distinguishes grafts, independent assemblies and protected intervals of inactivity. A body with operative support \(\{a,b\}\) can incorporate
an externally built replacement \(a'\) while \(b\) remains a
source-supported operative or recoverable role. The graft's external
origin is retained, and the host relay can continue. A passive old
template beside a separately assembled apparatus fails the causal
relay test. A cell can traverse a protected or repairable inactive
interval through retained material, whereas a mother cell's sole endospore is recorded as a separately established daughter if both
supports coexist before mother-cell lysis, can be traced separately and each has a nonempty family of constitutive witnesses under independent assays with matched ports. These conclusions depend on the assay. Whether the single-process convention captures individual identity in all natural cases remains open.

\subsection{Birth as the first establishment of a basal organisation}\label{ext:1587}
\label{sec:o14-birth}

An individual may enter the renewable revision core \(\mathcal B\) of Theorem~\ref{thm:birth} long after birth. Similarly, the resumption of activity after dormancy continues an existing life. Even the formation of a separate boundary need not mark birth, since a precursor may acquire a boundary before it develops the proposed basal organisation. At a registered boundary and scale, let \(E_t(U)\) mean that a constitutive profile of active, retained or recovering roles has been established. Let \(S_t(U)\) mean that the multiplicity test distinguishes this profile from the background and from any parent or composite. Let \(F_t(U)\) mean that the active or retained basal founding core of Section~\ref{sec:o16-basal-criterion} is present. Finally,
\(N_t^{\mathsf B}(U)\) says the support-complete past record
\emph{excludes every admissible} same-process continuation from an
\emph{earlier basally founded individual} into \(U\), under the
declared boundary and fission/fusion convention. It is determined
recursively from prior certified founding events and initially
extant roots. An unfounded physical precursor does not make
\(N_t^{\mathsf B}\) false. Lack of certification alone does not exclude a track, and symmetric fission without a convention can leave the
daughter verdict undetermined. Generative ancestry from a parent
does not negate \(N_t^{\mathsf B}\). A certified candidate basal
birth is the \emph{first} event at which
\(E_t(U)\land S_t(U)\land F_t(U)\land
N_t^{\mathsf B}(U)\) holds. It may occur within an older physical
precursor. The new basal profile need not be capable of meeting future challenges, fertile, self-revising or long-lived. If prior basal persistence is
positively certified, call the event a continuation. If the record
cannot decide, return \emph{undetermined}. We classify a basal profile already present at \(t_0\) as \emph{initially extant} and leave its birth time unspecified. Whether this operational criterion captures every biological birth remains open.

The distinction requires history. An active state \(A\) can be
reached from an unorganised precursor \(P\to A\) or by germination
of a previously established dormant profile \(D\to A\), with the
same instantaneous energy, constraint, and operation coordinates in
\(A\). A target defined solely by the state \(\{A\}\) counts both passages as
birth. A monitor that records lineage provenance, basal founding and prior basal roots counts the first as a candidate birth if \(A\)
establishes the founding core. It counts the second as continuation
of the already founded dormant profile. A later
\(A\to\mathcal B\) revision-core entry is a different event from
basal birth.
The matrix calculation below is a standard first-passage method
\citep{darling1953,norris1997}. Its application here depends on the physically registered target and the record of individual identity.

\begin{thm}[First-passage law for a marked birth certificate]\label{loc:core-physical-1385}
\label{thm:o14-birth-passage}
Let a finite, nonexplosive, time-homogeneous physically marked CTMC be
augmented with a finite monitor containing its role profile, lineage
source-role and separate-boundary records, basal founding-core status,
and the three-valued basal-birth decision above. The monitor updates deterministically from the
current augmented state and each event mark, so the augmented process
is again a finite CTMC. Start before any birth certificate in the
registered type family. Let \(K\) be the subgenerator on the finite
pre-certificate states, killed on the first certified birth of
\emph{any} registered type or competing dispersal of the candidate
before establishment, and let \(r^{(a)}\) be the vector of rates of
type-\(a\) first-birth exits. A jump that certifies a daughter as the mother cell lyses counts as the daughter's birth. Maternal lysis does not count as dispersal of the daughter before establishment. Assign any remaining
simultaneous birth/dispersal mark one disjoint competing-exit label
by this declared birth-first rule. This labels a physical event and
does not order its simultaneous parts in time. If distinct first births are simultaneous, give their joint mark one combined type when summing over types. On a birth exit the
competing pre-establishment dispersal time \(\tau_D\) is later than
the first certificate time \(\tau_B\). Then these times are stopping times, and
\[
\begin{aligned}
\Pr_i(\tau_B\in dt,\ \tau_B<\tau_D,\ \text{type }a)
   &=(e^{Kt}r^{(a)})_i\,dt,\\
u_i^{(a)}(s)
 &:=\mathbb E_i[e^{-s\tau_B};\tau_B<\tau_D,\text{type }a]\\
 &=\bigl((sI-K)^{-1}r^{(a)}\bigr)_i\quad(s>0).
\end{aligned}
\tag{\thesection-B1}\label{eq:o14-birth-law}
\]
If \(K\) is transient, the eventual type-\(a\) birth probability is
\(h^{(a)}=(-K)^{-1}r^{(a)}\), and the conditional mean birth time,
where \(h_i^{(a)}>0\), is
\[
\mathbb E_i[\tau_B\mid\tau_B<\tau_D,\text{type }a]
 =\frac{\bigl((-K)^{-2}r^{(a)}\bigr)_i}{h_i^{(a)}}.
\tag{\thesection-B2}\label{eq:o14-birth-mean}
\]
If \(K\) is not transient, the eventual probability is the
\(s\downarrow0\) limit of \(u^{(a)}(s)\), without assuming the invertibility of \(-K\). The law concerns the registered birth certificate. It does not establish a universal criterion for the onset of biological life.
\end{thm}
\begin{proof}\label{loc:core-physical-1428}
The monitor uses only the current state and past or present physical
marks. Role counterfactual response functions were calibrated in
advance. A test requiring a future episode stays pending until that episode is observed. Thus certificate and dispersal events are adapted, and
their first occurrence times are stopping times. The probability of
remaining in pre-certificate states until \(t\) is governed by the
killed semigroup \(e^{Kt}\). Multiplying by the marked exit-rate
vector gives the density in \eqref{eq:o14-birth-law}. Its Laplace
integral is \((sI-K)^{-1}r^{(a)}\). Indeed, for $s>0$ the maximal absolute row sum of $e^{(K-sI)t}$ is at most $e^{-st}$. Integrating its derivative gives the inverse. Under transience every row of $e^{Kt}$ has sum below one at a common finite time. Submultiplicativity gives geometric decay at multiples of that time, and the intervening factors are contractions. Thus $t e^{Kt}$ tends to zero and integration by parts gives \(\int_0^\infty t e^{Kt}r^{(a)}\,dt=(-K)^{-2}r^{(a)}\). Dividing by \(h_i^{(a)}\) gives \eqref{eq:o14-birth-mean}.

Monotone convergence gives the nontransient limit. This is the
continuous-time, history-augmented counterpart of the entry law in
Theorem~\ref{thm:birth}. The latter target is revision-core entry,
not biological birth.
\end{proof}

For a two-stage mother-to-spore model, let a mother support reach an
unestablished forespore stage at rate \(a\), then a first separately
supported retained spore stage at rate \(b\), with competing loss
rates \(d_M,d_F\). Take $a,b>0$ and exclude a prior continuing spore lineage. Assume the mother retains an independently assayed
role support through the \(F\to S\) event, and that \(S\) has a
basal retained founding core: its own retained roles have a positive
funded path to an active core without the mother or another active
builder. Thus \(S\) is certified as a distinct, basally founded
daughter rather than an unresolved instantaneous replacement.
Conditional on this declared mechanism, the
certificate probability and mean time given certification are
\[
\Pr_M(\tau_S<\tau_D)=
\frac{a}{a+d_M}\frac{b}{b+d_F},\qquad
\mathbb E_M[\tau_S\mid\tau_S<\tau_D]
=\frac1{a+d_M}+\frac1{b+d_F}.
\tag{\thesection-B3}\label{eq:o14-spore}
\]
Each required exit occurs first with probability equal to the corresponding rate fraction. Conditional on both exits, the holding times remain independent exponentials of rates $a+d_M$ and $b+d_F$. Vary later rates only while the retained founding test continues to pass.
A later germination rate does not enter this birth time because the
retained spore profile was already separately established. A bud can
be born while its parent continues. At symmetric fission, two new
supported daughter boundaries are observed, but lineage does not select
one as the parent's numerical heir. The strict birth verdict for each
remains convention-dependent or undetermined. Fertilisation and
embryogenesis likewise require a declared cell or organism-level
boundary: continuity of an oocyte-level process and establishment of
a new composite are different assays. The first-passage calculation alone cannot resolve these distinctions.

\subsection{Death and the loss of a route to recovery}\label{ext:1728}
\label{sec:o15-death}

Death cannot be defined as the loss of a future revision or repair
capacity. Proposition~\ref{prop:hl-terminal-active} exhibits a terminal interval of activity sustained by fuel after the reviser is irreversibly
lost. The relevant question is whether the focal individual still sustains a constitutive process or retains the material required to resume one within the original lineage. A failed finite restart
attempt is evidence about its probability, not a proof of zero
recoverability. A fission can end a chosen one-individual track while
supported descendants continue. That event must not automatically be
called physiological death.

The finite-state formulation is exact. Register a focal lineage root and
single-process convention, one physical boundary and observation
scale, and a finite family \(\mathcal E\) of admissible favourable
environmental actions, with all work reserves and guards represented
in the state and with admissible finite action sequences closed under
state-dependent concatenation. The controller can observe the augmented
state at jump times and hold a chosen action until the next jump.
An action can supply nutrients, conditions,
and cues, including an external catalyst when the retained focal roles
remain causally required for restart. It cannot count a wholly
external reconstruction as the old individual's return. Let the
finite marked CTMC state include the physical state and the lineage
source-role monitor. Partition the records that track the root into \(G\), where
the last required source-coloured constitutive role or enabling
relation has been physically lost; \(C\), a separately marked
fission, fusion, or assimilation for which one-individual identity
is not certified; and \(H\), the remaining unambiguous records.
Within \(H\), let \(A\) be the set of states with a present, source-coloured,
work-supported active role profile. Let \(M\subseteq H\setminus A\)
be the set of states with physically present source-coloured retained or recovering roles or joint enabling relations. The provisional \(M\)
mark records material and intervention evidence, not a chosen
minimum recovery probability. By the lineage no-gap rule, a state in
\(H\setminus(A\cup M)\) has no old-root constitutive relay into
\(A\) or \(M\). Later autonomous organisation from its matter would
receive a new root. Only actual transitions that satisfy their guards, respect the work budget and preserve the original root are allowed in the following graph.

For \(e\in\mathcal E\), write \(q^e_{xy}>0\) when such a transition
from \(x\in M\) to \(y\in M\cup A\) has positive rate. Set
\[
W_0=A,\qquad
W_{n+1}=W_n\cup
\{x\in M:\exists e\in\mathcal E,\ y\in W_n
\text{ with }q^e_{xy}>0\},\qquad
W_\infty=\bigcup_{n\ge0}W_n.
\tag{\thesection-D1}\label{eq:o15-return-kernel}
\]
The structural death-certificate set is
\(D=G\cup(H\setminus W_\infty)\), with \(C\) recorded as a
competing identity event rather than placed in \(D\). If a measurement of a retained role or transition is missing, the outcome is undetermined. The missing measurement cannot establish membership in
\(D\). The family \(\mathcal E\) and the permitted causal role of
external help must be declared before the verdict.

\begin{thm}[Irreversibility and the law of death for a single individual in a finite model]\label{loc:core-physical-1532}
\label{thm:o15-death}
Under the finite, complete, root-aware transition record just
specified, \eqref{eq:o15-return-kernel} stabilises after at most
\(|M|\) additions. For \(x\in H\setminus A\), membership in
\(W_\infty\) is equivalent to positive probability, under some admissible nonanticipative environmental policy and within some finite time,
of reaching \(A\) before either \(G\) or \(C\) without a gap in
the old-root relay. For \(x\in D\), this probability is zero under
every admitted policy. Once the old-root status enters \(D\), no
subsequent chemistry can restore \emph{that individual's}
continuity. A newly built organisation receives a distinct root.

For a fixed stationary policy \(\pi\) inducing a homogeneous Markov
chain on the augmented state space, let \(K_\pi\) be its
generator restricted to \(W_\infty\), killed on first entry into
\(D\) or \(C\). Let \(r_D\) be the column of death-exit rates from
\(W_\infty\). Starting in \(i\in W_\infty\), the time
\(\tau_D\) of first death certificate, competing with the first
identity event \(\tau_C\), satisfies
\[
\Pr_i(\tau_D\in dt,\tau_D<\tau_C)
  =(e^{K_\pi t}r_D)_i\,dt,\qquad
\E_i[e^{-s\tau_D};\tau_D<\tau_C]
  =\bigl((sI-K_\pi)^{-1}r_D\bigr)_i\quad(s>0).
\tag{\thesection-D2}\label{eq:o15-death-law}
\]
If \(K_\pi\) is transient, the probability of eventual death before an identity event is \(\bigl((-K_\pi)^{-1}r_D\bigr)_i\). Otherwise it is
the \(s\downarrow0\) limit in \eqref{eq:o15-death-law}. These are
first-passage laws for the declared certificate, not a derivation of
an independently validated universal biological death criterion.
\end{thm}
\begin{proof}\label{loc:core-physical-1564}
The sequence in \eqref{eq:o15-return-kernel} is increasing and can
add at most \(|M|\) states. Inductively, \(W_n\) contains exactly
the active states and retained states from which an admissible
old-root path of at most \(n\) positive-rate jumps reaches \(A\)
before \(G\) or \(C\). Every finite such path has positive
probability in a finite nonexplosive CTMC under a policy selecting
its required actions. Conversely, a return with positive probability in finite time contains some finite marked path, so its initial state
lies in a \(W_n\). A state in \(M\setminus W_\infty\) cannot have
an admitted transition into \(W_\infty\), or it would be added on
the next iteration. A state outside \(A\cup M\) cannot re-enter an
old-root relay by the stated no-gap rule. Thus the old-root death
status is absorbing, although the raw physical material may undergo
later reactions or contribute to a new individual. Under fixed
\(\pi\), the pre-event probability row is generated by the killed
semigroup \(e^{K_\pi t}\). Multiplication by \(r_D\) yields the
marked death-exit density, and integration against \(e^{-st}\)
gives the resolvent. Transience permits evaluation at \(s=0\).
Otherwise monotone convergence gives the stated limit.
\end{proof}

The theorem separates three cases without equating a future
capability with present existence. An active state in \(A\) is not
dead even if its reviser, fertility, or every future repair route has
already been lost. It may be \emph{dying}. An inactive retained state
in \(W_\infty\setminus A\) has a physical old-root return path.
Its chance of completing the path before competing failure may be
small. A state in \(D\) has neither current active support nor an
admissible same-individual return path. A transition into \(C\)
reports an identity event or ambiguity, not a death verdict.
The distinction is exact for this model. Biological use still needs
an independently defended boundary, action family, and basal-life
criterion.

The graph records the possibility of return, but the probability of return within a given time depends on kinetics. For $x\in M$ and a fixed stationary policy yielding a homogeneous generator,
let \(J_\pi\) be the generator restricted to the inactive retained
states \(M\), killed on every exit from \(M\), and let \(r_A\)
be its active-return exit-rate vector. Then
\[
p_x^\pi(T):=\Pr_x^\pi(\tau_A\le T,\tau_A<\tau_D\wedge\tau_C)
=\int_0^T(e^{J_\pi t}r_A)_x\,dt.
\tag{\thesection-D3}\label{eq:o15-recovery-profile}
\]
This is the active-exit flux integrated over the time spent in the retained block. States of \(M\) outside \(W_\infty\) cannot subsequently reach \(A\), so keeping them in the block does not change the answer.
In the two-clock retained state with return rate \(\eta>0\) and
irreversible loss rate \(f>0\),
\(p(T)=\eta(1-e^{-(\eta+f)T})/(\eta+f)\). It tends to zero as
\(\eta\downarrow0\), although every \(\eta>0\) leaves a structural
return path. To assess the chance of recovery before failure, we therefore need the full \(p_x^\pi(T)\) profile in addition to the test for the existence of a return path. The definition of death imposes no minimum recovery probability.
In a complete \emph{finite} model, one can choose a common detection threshold for all retained states that admit a return path. For each \(x\in M\cap W_\infty\), choose a witnessing policy and
finite horizon \(T_x\) with \(p_x(T_x)>0\). When this family is nonempty, the maximum horizon and any positive threshold below the minimum of these finitely many probabilities then work for all the corresponding policies, provided the other
role and fidelity tests pass. A coarser fixed assay may fail to
detect a very slow return. In that case the continuity record is
\emph{undetermined}, and the assay cannot establish death.

\begin{prop}[Failure to observe a return in finite time cannot exclude it]\label{loc:core-physical-1627}
\label{prop:o15-zero-unidentifiable}
Compare a retained-state CTMC with loss rate \(f>0\) and no return
reaction to one with the same loss reaction and an independent
return clock of rate \(\eta>0\). For any finite observation horizon
\(T\), the total-variation distance between their complete marked
path laws is at most \(1-e^{-\eta T}\le\eta T\). For \(n\)
independent paths it is at most \(n\eta T\). Thus no finite set of
failed restart observations can distinguish structural zero return
from every positive but arbitrarily slow return rate with certainty.
\end{prop}
\begin{proof}\label{loc:core-physical-1638}
Couple the two processes using the same loss clock and add only the
independent rate-\(\eta\) return clock in the second. Their full
marked paths agree until that extra clock rings. Its probability
of ringing by \(T\) is \(1-e^{-\eta T}\). The coupling inequality
gives the first bound. Couple \(n\) paths independently and use the
union bound for the second.
\end{proof}

In the terminally active system of Proposition~\ref{prop:hl-terminal-active}, the
\(C_{\rm core}\to A_{\rm terminal}\) lesion removes renewable
revision while the individual remains in an active constitutive
profile. Only the later \(A_{\rm terminal}\to F\) loss of that
profile enters \(D\), provided no retained
old-root return survives. In a protected dormant or recovering
state, membership in \(M\) and a positive guarded return route preserve the possibility of return within the original lineage even when current operation is absent. A
separately supported spore daughter can remain while the mother
enters \(D\). The daughter's generative ancestry does not keep the
mother's single-process track alive. Symmetric fission remains in
\(C\) unless extra physical asymmetry or an explicit identity
convention resolves it.
For a physical precursor that has never been basally founded,
entry into \(D\) is dissolution of that precursor under this assay.
Calling it the death of a living individual requires the additional
basal founding history.

\subsection{An independent basal criterion and its logical limit}\label{ext:1919}
\label{sec:o16-basal-criterion}

An independent basal criterion must avoid defining life in terms of renewable revision. It must also distinguish among structures supported by interventions instead of classifying them all as living. We therefore state a
\emph{candidate physical predicate} \(\mathsf B_{\rm phys}\), whose
causal foundation is related to established closure-of-constraints
accounts \citep{orgClosure,montevil2016}. Here we distinguish the candidate predicate from \(\mathsf K\) and \(\mathsf R\), specify assays for roles, boundaries, provenance and timing, and relate the predicate to the history from birth to death. Whether it
identifies all and only natural living individuals is a distinct
claim.

Fix a candidate boundary \(U\), a material-constraint scale
\(\tau\), a favourable environmental family, and a complete finite
marked role record. At a state with an active, separately
assayable role profile, choose one of its minimal constitutive
supports \(S\). Choose a finite, guarded, positive-probability
\emph{joint operating episode} beginning at the assessed state:
the episode preserves a role support throughout, actually executes
the proposed internal role-maintenance channels with all work
debits paid, and uses no active external builder. At least one
channel of the proposed core is enabled at the assessed state.
Form a directed bipartite \emph{constitutive feedback graph} from
(a) the on-board material-constraint roles in \(S\) and (b) the
internal, work-debited channels executed on this one episode.
Put \(c\to p\) only when a matched intervention on role \(c\)
changes channel \(p\)'s propensity beyond the declared diagnostic
tolerance at its episode state. Put \(p\to c\) only when removing
\(p\), with passive supplies and other jointly required roles held
fixed, reduces the retention, efficacy, or internal production of
\(c\)'s constraint role beyond that tolerance. The latter is
maintenance of the \emph{role}, not a requirement that every atom
be replaced or that the role can be repaired after arbitrary future
damage. Independent routes available only in incompatible states
or sharing an unavailable final work packet cannot be combined into
one feedback graph.

Call this an \emph{active basal founding core} if the graph has a
strongly connected component containing (i) a material role whose
intervention changes the focal boundary's exchange or retention of
an indispensable support, and (ii) an internal work-transducing
channel, with at least one role--channel--role feedback circuit.
The component and its internally supported or passively retained
dependents must cover all indispensable roles of the selected
minimal support during the registered operative interval, and no
active external builder may be indispensable to that support.
Passive feedstock, exergy, and environmental cues are permitted.
The criterion asks for an \emph{ongoing reciprocal causal relation}
at founding, not unlimited future repair. A retained, separately
assayable role profile has a \emph{retained founding core} when its
source-coloured material roles already carry an intervention-certified
joint enabling relation of the prospective active core, and have a
positive, funded, uninterrupted return path to an active founding core under the declared
favourable family. Its entire finite-window return profile is also
recorded. A positive path alone does not assert reliable revival.

For a registered physical root \(r\), let \(t_b\) be its first
certified basal founding event. This can occur after its
physical boundary was already established, or at the establishment
of a separately supported daughter. Say that
\(\mathsf B_{\rm phys}(r,t)\) holds when such a \(t_b\le t\) exists
and an unbroken single-process track of this root from \(t_b\) reaches
\(t\) without entering the death set or an unresolved
identity event. A root first encountered after founding is
\emph{initially extant}: its founding history must be supplied or
its status is undetermined. This condition on the founding history allows a
terminally active individual to remain \(\mathsf B_{\rm phys}\)
after losing a present feedback or future repair route. An active
daughter with no renewal capacity can also be assessed through a
founding core that maintains an operative role even though it cannot
restore it after later damage.

\begin{thm}[Finite basal assay and separation from revision]\label{loc:core-physical-1742}
\label{thm:o16-basal-assay}
In an effective finite, support-complete, physically marked and
intervention-calibrated model with decidable comparisons, a finite monitor and the stated boundary and identity
conventions, the active and retained founding-core predicates and
\(\mathsf B_{\rm phys}\) are decidable and invariant under every
isomorphism preserving the marks, interventions, work transactions,
and source-role records. The status predicate is determined by the
registered physical history and calibrated counterfactual laws,
without a life label or an \(\mathsf R\) verdict. In the finite
fuel-paid reaction class there are models and intervals with
\(\mathsf B_{\rm phys}=1\) and \(\mathsf R=0\). Hence the
pointwise identity \(\mathsf B_{\rm phys}\iff\mathsf R\) fails.
This theorem does not prove that the candidate agrees with an
independent biological classification.
\end{thm}
\begin{proof}\label{loc:core-physical-1758}
For each finite support, first evaluate every required intervention at its actual state. Tag a transition by the roles whose guards and causal comparisons hold there. A path in the product of the state graph with the mask of executed tags updates that mask by union. Restrict it to paid, support-preserving transitions and update the order and deadline monitor at each step. Induction on the path length identifies the reachable masks with collections realised on one physical history. Combining masks obtained on incompatible paths would invalidate this test. For each completed mask, check the prescribed strongly connected role component. Backward reachability to a qualifying resumption gives the retained cases. Mark the first establishment, then iterate the rooted relay until death, separation or ambiguity. Each finite test commutes with any relabelling preserving the input marks, law and transactions. When exact real parameters cannot be compared effectively, the construction gives a mathematical criterion without guaranteeing a decision procedure for arbitrary representations.

For strict separation, use a bounded, fuel-paid compartment with
two necessary material roles \(b,c\): \(b\) constrains the
compartment's exchange and fuel uptake, and \(c\) catalyses the
internal work-paid process maintaining \(b\)'s effective boundary
role. Uptake constrained by \(b\) pays an internal process that
maintains \(c\)'s catalytic efficacy. Give each role a fresh and
a worn material instance with the same effect on the operative
process generator but a larger physical loss hazard when worn.
Start with both roles worn and two dedicated stored work packets from fuel. Each of \(p_b,p_c\) consumes one packet and replaces its worn instance from passive precursors at rate one while the other role is present. For each role, take independent clocks for baseline loss and the additional loss due to wear, each of rate $.01$. Both roles are necessary for the operating process, which draws on separate fuel at rate four while supported and has rate zero on removal. At unit time the residence probability is at least $e^{-.04}>.9$, and operation probability is at least $e^{-.04}(1-e^{-4})>.1$.

Couple the baseline with suppression of one replacement, using common proposal clocks. Suppression cannot improve retention. Require both replacement proposals before $1/2$, no baseline or other excess loss through time one, and the first excess proposal on the tested role in $(1/2,1]$. Keep unused proposal clocks running after replacement. On this event the tested role is lost only under suppression. The retention difference is at least
\[
 (1-e^{-.5})^2 e^{-.03}(e^{-.005}-e^{-.01})>0 .
\]
This bound also applies to the second replacement at its episode state.
Start its unit test window there and retain the unused clocks of the
already fresh role as independent proposals with no physical effect.
Choose a diagnostic tolerance below that margin.

The graph has the intervention-certified circuit
\(b\to p_c\to c\to p_b\to b\). Both processes are paid by
passive external fuel, and no active builder is imported. This is
an active founding core. Let the jointly supported state first be
reached from a separately tracked, unfounded precursor at a marked
event \(t_b\), with no earlier basal root. The event then certifies
basal founding, and its realised source-supported interval has
\(\mathsf B_{\rm phys}=1\). The replacement changes matter and
degradation age, but not the role's operative constraint
configuration or the process generator it modulates. Specify no
other channel that changes that configuration across the registered
revision challenges. Then \(\mathsf R=0\) by Definition~\ref{def:physical-revision} and the nontrivial-challenge clause of
Definition~\ref{def:v6-renewable-continuity}. The construction can
have ordinary loss clocks, so it does not rely on immortality or
indefinite self-repair.
\end{proof}

Several limiting cases illustrate how the criterion depends on the specified mechanism. A
protocell passes if its measured boundary, catalytic, and work
channels supply the reciprocal core. A vesicle with only passive
assembly does not. A dormant spore uses a retained founding path,
while a sterile or terminally damaged established organism may
continue on its actual supported track after losing future repair
or reproduction. An isolated virion whose only route to new
constitutive operation requires host construction does not pass at
the isolated-virion boundary. An infected-cell composite is assessed
separately. A simple flame model with a thermal field but no
internally maintained \emph{material} constraint, and an unbounded
autocatalytic bath with no individuated maintained boundary, fail
the stated founding test. A compartmentalised autocatalytic system
or a physically self-repairing artificial apparatus may pass if its
measured roles genuinely meet the same assay. These are consequences
for the stated models, not factual classifications of every
protocell, flame, virus, or artificial system.

\begin{prop}[Identification with natural life requires an independent premise]\label{loc:core-physical-1813}
\label{prop:o16-life-independence}
Let \(T_P\) be any consistent set of SRC physical axioms and
mathematical consequences that does not constrain a separate
predicate \(L(r,t)\) of independently classified living status.
Suppose one model of \(T_P\) has at least one candidate \((r,t)\).
Then \(T_P\) entails neither
\(\forall r,t\,[L(r,t)\leftrightarrow
\mathsf B_{\rm phys}(r,t)]\) nor its negation.
\end{prop}
\begin{proof}\label{loc:core-physical-1823}
Keep that model's complete physical interpretation fixed. Expand
it once by assigning \(L\) exactly the extension of
\(\mathsf B_{\rm phys}\). Expand it again by reversing \(L\) on
one candidate pair. Both expansions satisfy every axiom of
\(T_P\), since \(L\) occurs in none. The displayed universal
sentence holds in the first expansion and fails in the second.
Therefore neither it nor its negation follows from \(T_P\).
\end{proof}

The physical definition has testable consequences even when its correspondence with natural life is unresolved.

Once the boundary and the nontrivial revision demand are fixed, we can compare the effects of different challenges. Fix \(B,\tau_0,Z,z_0\), physical safe sets,
incumbent modes, and a common nonempty repeated
revision-edge set \(E_0\). Consider records
\(\mathcal R_1,\mathcal R_2\) using the same physical
channels and return semantics. Write
\(\mathcal R_1\preceq\mathcal R_2\) when
\(E_1\subseteq E_2\),
\(\mathcal D^1_z(x)\subseteq\mathcal D^2_z(x)\),
and \(\overline C^2_z\subseteq\overline C^1_z\)
for every \(z\) and \(x\in\overline C^2_z\), while both
graphs contain \(E_0\) and satisfy the structural test's recurrence condition.
The inclusion of eligible regions accounts for newly
required reaction guards. The relation compares added
challenges or diagnostic damage at a fixed recovery window.
It does not order different physical boundaries.

\begin{prop}[Monotone scope atlas and minimal failures]\label{loc:core-physical-1853}
\label{prop:v7-scope-frontier}
For a finite guarded network, let \(W^*(\mathcal R)\)
be the greatest fixed-point family of Proposition~\ref{prop:v6-life-fixed-point}. If
\(\mathcal R_1\preceq\mathcal R_2\), then
\[
 W^*_z(\mathcal R_2)\subseteq W^*_z(\mathcal R_1)
 \quad\text{for every }z.
\]
Thus, within any finite predeclared partially ordered atlas
of comparable records, the records passed by a fixed active
\(x_0\) form a down-set. Its failure set is an up-set
represented by its minimal failing records. This finite
antichain is a \emph{capacity frontier}: it identifies
which combination of added environmental edges, reaction
guards, or independently calibrated damage classes first
destroys repeatable paid return.
Suppose only the deadline for first completion changes. Assume that shorter witnesses remain admissible, that no additional waiting period is required and that the environment remains in each challenged regime long enough for both windows. Then \(T_1\le T_2\) implies
\(W^*(T_1)\subseteq W^*(T_2)\).
\end{prop}
\begin{proof}\label{loc:core-physical-1876}
Let \(\mathcal F_i\) be the scoped fixed-point operator for
\(\mathcal R_i\). If \(U_z\subseteq V_z\) for all \(z\),
every paid path ending in \(U_z\) also ends in \(V_z\).
A state satisfying the larger edge and damage demands of
\(\mathcal R_2\), with a target family \(U\), therefore
satisfies the smaller demands of \(\mathcal R_1\) with
target family \(V\). In particular,
\(\mathcal F_2(U)_z\subseteq\mathcal F_1(V)_z\).
Start their descending fixed-point iterations from
\(\overline C^2_z\subseteq\overline C^1_z\)
and induct on the iteration number. At stabilisation this
gives the claimed inclusion. The shared \(E_0\) ensures
that the nontrivial revision clause has the same meaning
for both passing records. Hence failure is upward closed
and, in a finite poset, is generated by its minimal elements.
Finally, a safe path completed by \(T_1\) is completed by
\(T_2\ge T_1\), so the same induction gives the time
inclusion. For a homogeneous finite-rate continuous-time chain with no
time guards or deterministic delay, the binary structural relation is
identical for all \(T>0\). Its actual
completion probability can still depend on time.
\end{proof}

\paragraph{Operational consequence.}
Reporting the full scope and frontier of an assay makes the effects of the chosen boundary and stress visible. At a one-cell boundary, separately trace
fuel, passive feedstock, and any host or technician repair.
At a host-inclusive boundary, repeat the ledger and ancestry
test instead of importing the one-cell verdict. Record
constraint residence and process-change curves across
\(\tau_0\), then challenge only the predeclared recurrent
environmental edges. Deliver a dose grid whose immediate
material effects and lineage retention are measured before
observing repair, and report both the structural positive-path
result and the measured safe-return probability as a function
of \(T\). A dormant state is assayed through its independently
specified return event before the active graph begins. These
records distinguish lack of a reaction channel, slow recovery,
rare stochastic success, and boundary dependence. A biological
identity claim still needs an independently defended quantifier
over such records and independent life classifications. The
fixed-point theorem alone supplies neither.

For a mature erythrocyte, register membrane and metabolic
constraint modes, acute nonlytic damage doses, and recurrent
environmental edges before testing whether the cell has both a funded internal route that changes the generator and a repair path. If such a cell is
independently classified as living and repeatedly fails every
predeclared admissible cell-level record, $H_{\rm L}$'s necessity is
challenged. Broadening its boundary after that result would change
the test. A spore record separately fixes the protected restart
event and the post-restart active graph. An isolated virion record
and an infected-cell record assign host synthesis to different
ledger sides and must not be pooled into one verdict.

\subsection{Recurrent ecological exposure}\label{ext:2212}
\label{sec:v8-ecological-quantifier}

One proposed rule requires renewable self-revising
continuity under every environmental change occurring
recurrently in a focal lineage's independently measured
ecological niche. This uses an independent ecological
exposure law rather than a chosen laboratory challenge. The
rule is precise, but it does not follow that it is the
universal quantifier needed by $H_{\rm L}$.

Fix a material boundary, ancestry rule, diagnostic damage
interventions, constraint scale \(\tau_0\), physical safe
sets, and recovery window \(T>0\) before testing return.
Let the external regimes \(Z_t\) follow a finite-state
time-homogeneous continuous-time Markov chain, started at a
predeclared \(z_0\), with rates measured independently of candidate
survival. Record the path to first entry into a closed communicating
class, including the entry regime and the material state reached.
A transient regime has zero limiting occupancy even if every path
to a class passes through it. Its outgoing edges therefore cannot
be recovered from stationary flux.

Within each class entered with positive probability, start the recurrent
challenge graph at its entry regime and use the stationary law \(\pi\)
of that class. For \(e=(z,z')\) in the class, define the
qualified exposure flux
\begin{equation}
 J_e(T)=\pi_zq_{zz'}\,
       \Pr_{z'}(\text{new regime lasts at least }T)
       =\pi_zq_{zz'}e^{-q_{z'}T},
 \label{eq:v8-exposure-flux}
\end{equation}
where \(z\ne z'\), \(q_{zz'}\) is the transition rate and
\(q_{z'}\) is the total exit rate. The \emph{all-positive exposure rule}
includes every edge with \(J_e(T)>0\) in this class. These are precisely
the positive-rate edges, so every regime in the class is reachable
from its entry regime. Register the graph from external measurements
and retain the nonempty recurring revision demand of
Definition~\ref{def:v6-renewable-continuity}. A class without such a
demand supplies no test of renewable revision.

For a universal recurrent test, check every reachable class and every
admitted entry condition. To assess continuity from \(z_0\) also
check the required paid, safe, same-lineage passage into the
corresponding core along the declared entrance paths. For a probability
from \(z_0\), average conditional probabilities over the entrance law,
counting prior failure as failure. For long-run exposure alone, average
the class fluxes with the environmental class entrance probabilities.
When the environment is irreducible, the entrance time is zero
and there is just one class.
If the maximal all-positive graph is itself registered, a
universal requirement over its nested subgraphs is equivalent
to passing that maximal graph: the latter is one of the tests,
and any recovery-core family for it restricts to a subgraph
with the same boundary, safe-set semantics, and revision
demand. This elementary implication does not require a
finite-state material process.

\begin{thm}[Obstruction due to rare recurrent exposure]\label{loc:core-physical-1976}
\label{thm:v8-rare-exposure}
One can fix a bounded-store, finite-component, fuel-paid,
ancestry-preserving piecewise-deterministic material apparatus \(M\),
a boundary, a diagnostic set, \(\tau_0\) and \(T>0\) for which
there are environmental laws \(P_\delta\), \(\delta\geq0\),
with the following properties.
\begin{enumerate}
\item \(M\) satisfies Definition~\ref{def:v6-renewable-continuity} under the maximal
all-positive exposure graph of \(P_0\);
\item \(M\) fails under the maximal all-positive graph of
every \(P_\delta\) with \(\delta>0\), although the added
exposure leaves its material apparatus intact at entry and
has arbitrarily small qualified flux. No protected dormant
state or internally powered restart is available in that
added regime;
\item for every fixed \(H<\infty\), the environment-path
laws on \([0,H]\) obey
\begin{equation}
 \|P_\delta^{[0,H]}-P_0^{[0,H]}\|_{\rm TV}
 \leq1-e^{-\delta H}\leq\delta H.
 \label{eq:v8-environment-tv}
\end{equation}
For each \(\delta>0\), the external environment almost surely enters the added regime infinitely often for periods of at least \(T\).
\end{enumerate}
If \(\widehat L\in\{0,1\}\) estimates this
all-positive scoped verdict from an environmental
record of length \(H\), with \(1\) meaning pass, then
\begin{equation}
 P_0(\widehat L=0)+P_\delta(\widehat L=1)
 \geq e^{-\delta H}.
 \label{eq:v8-exposure-test}
\end{equation}
Therefore an exposure-complete universal quantifier cannot
also give a verdict continuous under finite-window
ecological-law perturbations on this class. Quantifying
over almost every infinite exposure history does not remove
the added regime. Excluding it requires a further,
independently defended severity, frequency, timescale,
or scope rule that the current physical axioms do not supply.
In particular, \(P_\delta\to P_0\) in the topology of total-variation
convergence on every finite observation window, while the
all-positive verdict does not converge.
\end{thm}
\begin{proof}\label{loc:core-physical-2023}
Take the regular vector-resource apparatus in the positive
parameter region of Theorem~\ref{thm:renewable}, with two
internally paid, replenishable routes \(c_0,c_1\) matched
to regimes \(z_0,z_1\). Choose its ordinary repair and
diagnostic channels so that structural recovery cores exist for
the recurring graph \(z_0\leftrightarrow z_1\).
Alternatively, use the two ordinary routes of
Theorem~\ref{thm:v7-identifiability} at a fixed positive
restoration rate.
The retained scaffold supplies the same ancestry chain on
every safe repair and revision path. Fix this material law
and all diagnostic and timing records throughout.

Add a measured external regime \(z_\dagger\) in which neither
route nor any other internal channel of \(M\) takes up work
or repairs an indispensable component. Let the bounded
on-board work coordinate be \(e\in[0,E]\).
The material process has discrete paid reaction jumps and,
only in \(z_\dagger\), deterministic flow
\(\dot e=-\ell\) until the absorbing failure state at
\(e=0\), for \(\ell>0\) and \(T>E/\ell\).
This is a finite-component PDMP, not a finite-state
continuous-time Markov chain with a stochastic leak.
No reaction there can enter a protected
dormant mode, arrest the leak, or prepare an internally
powered restart. Take entry from an intact precharged core with positive reserve. At entry its
scaffold and positive reserve remain intact, so an
immediate-dispersal screen does not exclude it. Generator
and ledger measurements give an empty eligible active
region \(\overline C_{z_\dagger}\): no state has the
required uptake and repair guards. Any structural graph containing
an edge into \(z_\dagger\) therefore lacks a nonempty
recovery-core family. The apparatus cannot survive even a single qualifying episode of length \(T\) on stored work alone. Its reserve is depleted by time \(E/\ell<T\).
The empty eligible region alone already makes the
all-positive \emph{active} structural graph fail. The deterministic leak also rules out survival on stored work.

Let \(P_0\) switch between \(z_0,z_1\) at rate \(a>0\)
in each direction, start at \(z_0\), and never visit
\(z_\dagger\).
For \(\delta>0\), retain those switches, add a
rate-\(\delta\) transition from either base regime
to \(z_\dagger\), and return from \(z_\dagger\) to \(z_0\)
at rate \(\gamma>0\), again starting at \(z_0\).
The three-state environment is
irreducible. Its stationary mass in the added regime is
\(\pi_\dagger=\delta/(\delta+\gamma)\).
The aggregate rate of entries followed by sojourns of
at least \(T\) is
\begin{equation}
 J_\dagger(\delta,T)
 =\frac{\delta\gamma}{\delta+\gamma}e^{-\gamma T}>0,
 \qquad J_\dagger(\delta,T)\longrightarrow0
 \quad(\delta\downarrow0).
 \label{eq:v8-rare-flux}
\end{equation}
Thus the added edge belongs to every \(P_\delta\)
all-positive graph for \(\delta>0\), but not to that of
\(P_0\). This is an active required edge by the predeclared
rule: positive qualified flux alone selects it, before
the candidate's return outcome is checked. The first
two conclusions follow.

Couple \(P_\delta\) and \(P_0\) with the same base-switch
clocks and a separate rate-\(\delta\) proposal clock
for entry to \(z_\dagger\). The paths agree until its
first ring. The chance of a ring by \(H\) is
\(1-e^{-\delta H}\), proving
\eqref{eq:v8-environment-tv} by the coupling inequality.
The two-point testing inequality
\(P_0(A^c)+P_\delta(A)\geq
1-\|P_\delta-P_0\|_{\rm TV}\), with
\(A=\{\widehat L=1\}\), proves
\eqref{eq:v8-exposure-test}.
For \(\delta>0\), finite irreducibility makes
\(z_\dagger\) recurrent. Its successive sojourns are
independent \(\operatorname{Exp}(\gamma)\) variables,
each lasting at least \(T\) with probability
\(e^{-\gamma T}>0\). Infinitely many qualify almost
surely. The exposure rule, ancestry, and physical guards
were fixed without an $H_{\rm L}$ label.
\end{proof}

The theorem leaves the living status of \(M\) open. Even complete records of exposure, ancestry, work and physical guards cannot make the universal test of $H_{\rm L}$ stable if it includes every edge with positive exposure. Sampling only lineages that avoid the added regime over a finite horizon can hide the edge: that
event has probability \(e^{-\delta H}\). An independent
environmental survey avoids this survivor selection, but
still needs a rule deciding which positive fluxes enter
the universal test.
Allowing a protected dormant start does not change this example because its active starting state has no protected dormant
successor or descendant-supported restart path in
\(z_\dagger\). A rule that exempts a regime because a
lineage can wait in dormancy until the prior regime returns
is a different quantifier and must specify that exemption
before the outcome is known.

\begin{cor}[The exposure cut-off introduces an additional scale]\label{loc:core-physical-2125}
\label{cor:v8-cutoff-profile}
Suppose a predeclared rule includes an incoming edge to
the added regime if and only if its aggregate qualified entry flux
\(J_\dagger\) is at least \(\eta>0\),
and the two base revision edges remain included.
Use only regimes accessible from the preparation through the retained edges. The aggregate test applies to entry into the new regime. An outgoing edge of a regime that has never been reached cannot bring the system there.
The smaller qualified flux of the base edges is
\begin{equation}
 J_{\rm base,min}(\delta,T)
 =\frac{\gamma a^2}{(\delta+\gamma)(2a+\delta)}
   e^{-(a+\delta)T}.
 \label{eq:v8-base-flux}
\end{equation}
For
\(0<\eta<\gamma e^{-\gamma T}\), the rule's verdict
changes at the rate
\begin{equation}
 \delta_\eta=
 \frac{\eta\gamma e^{\gamma T}}
      {\gamma-\eta e^{\gamma T}}.
 \label{eq:v8-cutoff-rate}
\end{equation}
The material reaction law and ancestry are unchanged across
this crossing. The cut-off \(\eta\), or an equivalent
rule based on finite lifetime or reliability, needs independent
justification. It is not derived by the scoped fixed point.
In particular, the crossing marks a transition from passing the two-regime test to failing the enlarged test whenever
\(\eta<J_{\rm base,min}(\delta_\eta,T)\).
Then both base edges stay included in a neighbourhood of
\(\delta_\eta\).
\end{cor}
\begin{proof}\label{loc:core-physical-2158}
Equation~\eqref{eq:v8-rare-flux} is strictly increasing
from zero to \(\gamma e^{-\gamma T}\).
Solving \(J_\dagger(\delta,T)=\eta\) gives
\eqref{eq:v8-cutoff-rate}. Stationary balance gives
\(\pi_1=\gamma a/[(\delta+\gamma)(2a+\delta)]\).
The \(z_1\to z_0\) edge has the smaller base flux,
yielding \eqref{eq:v8-base-flux}. Suppose both base edges remain included. Below the crossing, the graph contains the funded base revision demand and passes the test. At or above the crossing, an edge leads to a regime with an empty eligible region, so the graph fails. All physical machine channels remain fixed.
An exit from the added regime may clear its own threshold earlier. Until an incoming edge qualifies, that exit has no source in the reachable graph. A rule requiring individual incoming edges to clear a threshold would use their separate fluxes instead.
The strict base-flux condition is attainable: as
\(\eta\downarrow0\), \(\delta_\eta\downarrow0\) while
\(J_{\rm base,min}(\delta_\eta,T)\to
(a/2)e^{-aT}>0\).
\end{proof}

\paragraph{Implications for a biological assay.}
For a predeclared cell, spore, virion, or host-inclusive
boundary, estimate external regime transition and dwell
rates without selecting only surviving lineages. Trace
organisational ancestry and label repair ports before
challenging the candidate. A rare regime that preserves
the apparatus at entry but has no internally funded
uptake/repair path must be recorded as such. Its rarity
does not make it absent from an all-positive universal
test. The SRC classification therefore depends on the independently chosen exposure cut-off and recovery window. Interpreting it requires evidence about the physical channels and the probability of recovery within that window. If an independently
classified living system fails at a predeclared
ecologically recurrent edge, that challenges $H_{\rm L}$ under
the all-positive quantifier. Excluding the edge after
seeing the result changes the hypothesis being tested.
Passing one family of exposure tests cannot establish necessity and sufficiency for life.

\subsection{Causal regimes and rare exposure under an existential criterion}\label{ext:2477}
\label{sec:v9-ecological-scope}

Theorem~\ref{thm:v8-rare-exposure} shows that requiring success on \emph{every} recurrent challenge of positive flux makes the verdict sensitive to arbitrarily small changes in the ecological law over a finite window. One might
instead ask whether the organisation passes \emph{some} recurrent graph that requires revision. The following result tests that
alternative without adopting it as $H_{\rm L}$.

First, a measured environment can carry redundant labels. Let
\(Z_t\) be an exogenous finite-state continuous-time Markov chain
with generator \(Q=(q_{zu})\). Conditional on \(Z_t=z\), let the
material system have a finite-state reaction generator \(L_z\).
Use additive joint dynamics, so an exogenous jump and a material jump never occur together.
The \emph{material signature} \(s(z)\) includes \(L_z\), its
work/material transaction marks, its measured eligible and safe
regions, its diagnostic interventions, and its incumbent constraint
mode. All signatures are measured before an SRC return verdict.
For cumulative costs, use finite sufficient flags when available, or apply the argument to the marked generator. A finite horizon alone does not bound the number of reactions.

Form the initial partition \(\mathcal P_0\) of \(Z\) by grouping regimes with equal values of
\(s(z)\). Iteratively split each block so that \(z,z'\) remain
together in \(\mathcal P_{k+1}\) exactly when they were together in
\(\mathcal P_k\) and
\begin{equation}
 \sum_{u\in D}q_{zu}=\sum_{u\in D}q_{z'u}
 \qquad\text{for every }D\in\mathcal P_k.
 \label{eq:v9-partition-refinement}
\end{equation}

\begin{prop}[Causally adequate finite-regime quotient]\label{loc:core-physical-2229}
\label{prop:v9-causal-quotient}
The refinement stabilises after finitely many splits at the unique
coarsest partition \(\mathcal P_*\) that both preserves the measured
material signatures and is strongly lumpable for \(Q\). The pair
\((X_t,[Z_t]_{\mathcal P_*})\) is an exact Markov projection of the
joint material-environment process with the projected initial law and all needed marks retained. Consequently, replacing \(Z\) with \(Z/\mathcal P_*\) preserves the probability of every event measurable from the material trajectory and the quotient environmental trajectory, including every such finite-horizon success probability. This removes mere
environmental relabellings before a challenge graph is selected.
It does not exclude any regime with a distinct uptake, repair,
damage, or revision law.
\end{prop}
\begin{proof}\label{loc:core-physical-2243}
Each strict iteration splits at least one finite block, so the
procedure stops after at most \(|Z|-1\) strict refinements. At the
fixed partition, \eqref{eq:v9-partition-refinement} makes the
aggregate rate \(\bar q_{CD}=\sum_{u\in D}q_{zu}\) independent of
the representative \(z\in C\). Equality of material signatures
makes \(L_C=L_z\) and the marked transactions well defined.
For any test function \(f(x,z)=g(x,[z])\), the joint generator gives
\[
 \mathcal L f(x,z)=L_{[z]}g(\cdot,[z])(x)
 +\sum_{D\ne[z]}\bar q_{[z]D}
   \bigl(g(x,D)-g(x,[z])\bigr),
\]
which depends on \(z\) only through its block. Hence the projected
finite-state process has the displayed generator and the stated
trajectory law. To prove coarseness, let \(\mathcal R\) be any
signature-preserving strongly lumpable partition. It refines
\(\mathcal P_0\). If it refines \(\mathcal P_k\), equality of its
aggregate rates to each of its own blocks implies equality to any
union forming a \(\mathcal P_k\) block. Therefore it refines
\(\mathcal P_{k+1}\). Induction gives refinement of
\(\mathcal P_*\). This applies the standard strong-lumpability condition to the measured material signature
\citep{histLump}.
\end{proof}

The quotient presumes that the environmental generator \(Q\) is
exogenous and that all material signatures are measured at the
declared boundary. If the organisation changes its own exposure,
the joint generator must include that feedback. An independently
measured external \(Q\) alone no longer describes the local
challenge law. Biological niche construction makes this distinction
substantive
\citep{histNiche}.
The quotient
also leaves the rare hostile regime separate, since that regime
has a different material uptake and repair signature.

Fix a boundary, ancestry rule, safe and eligible regions,
diagnostic set, constraint scale, recovery window \(T>0\), and
initial regime \(z_0\) as in Definition~\ref{def:v6-renewable-continuity}. For an environmental law \(P\),
let \(G_+(P)\) be its graph of recurrent regime edges with
positive qualified exposure flux as in
\eqref{eq:v8-exposure-flux}, after any exact causal quotient.
Take \(G_+(P)\) and \(z_0\) within one recurrent class, using
the regime and material state at entry as starting data. With a
transient preparation, apply this test to each admitted class
entry and assess the entrance passage separately as above.
Define the \emph{existential recurrent-graph proposal}
\(\mathsf E(P)=1\) when some subgraph of \(G_+(P)\), containing
\(z_0\) and admitting arbitrarily long words with a repeated
measured revision-demanding edge, satisfies Definition~\ref{def:v6-renewable-continuity} from the fixed initial material
state. Otherwise set \(\mathsf E(P)=0\). The graph may not be
chosen by observing successful returns: \(G_+(P)\) and revision
demands come from external exposure and reaction-generator
measurements, and the existential quantifier is declared in
advance. This rule is a test of a proposed $H_{\rm L}$ quantifier, not a
definition of biological life.

\begin{thm}[Obstruction due to rare challenges that require revision]\label{loc:core-physical-2300}
\label{thm:v9-rare-favorable}
One can fix a two-route apparatus \(M\) with a bounded work store, fuel-funded operations and preserved ancestry, an initial active state \(x_0\) in regime \(z_0\), and environmental laws \(P_\delta\),
\(\delta\ge0\), for which
\begin{equation}
 \mathsf E(P_0)=0,
 \qquad \mathsf E(P_\delta)=1\quad(\delta>0),
 \label{eq:v9-existential-jump}
\end{equation}
while, for every finite observation horizon \(H\),
\begin{equation}
 \|P_\delta^{[0,H]}-P_0^{[0,H]}\|_{\rm TV}
 =1-e^{-\delta H}\longrightarrow0.
 \label{eq:v9-rare-favorable-tv}
\end{equation}
The rare regime changes the material generator and is therefore
not removed by Proposition~\ref{prop:v9-causal-quotient}. For every
\(\delta>0\), its qualified episodes occur infinitely often
almost surely in the external environmental process. Replacing the universal requirement by an existential one thus shifts the instability at zero flux to a rare
\emph{revision-demanding} challenge. The added regime is
``favourable'' only to this proposed verdict. It need not benefit
the material apparatus.
\end{thm}
\begin{proof}\label{loc:core-physical-2327}
Take the fixed paid two-route apparatus used for the passing
\(z_0\leftrightarrow z_1\) graph in the positive parameter region
of Theorem~\ref{thm:renewable}, with both active route states,
ordinary repair, and a consumed but replenished reviser.
An alternative with these recovery properties is the compartment of
Theorem~\ref{thm:v7-identifiability} at any fixed positive restoration rate.
Implement its finite paid operations as bounded positive-rate
reaction channels, so each required safe path has positive
probability of completion before the predeclared \(T>0\).
Its route \(c_0\) is the
incumbent in \(z_0\), and a switch to \(z_1\) requires the
generator-tested material change to \(c_1\). Fix the entire
apparatus, material boundary, \(x_0\), and diagnostics for all
\(\delta\).

Under \(P_\delta\), let \(z_0\to z_1\) have rate \(\delta\)
and \(z_1\to z_0\) rate \(\gamma>0\), starting at \(z_0\).
For \(\delta>0\), the chain is irreducible, with
\(\pi_0=\gamma/(\gamma+\delta)\) and
\(\pi_1=\delta/(\gamma+\delta)\). Its qualified edge fluxes
are
\begin{equation}
 J_{01}(\delta,T)=
 \frac{\gamma\delta}{\gamma+\delta}e^{-\gamma T},
 \qquad
 J_{10}(\delta,T)=
 \frac{\gamma\delta}{\gamma+\delta}e^{-\delta T};
 \label{eq:v9-favorable-fluxes}
\end{equation}
both are strictly positive. The graph
\(z_0\leftrightarrow z_1\) belongs to \(G_+(P_\delta)\), admits arbitrarily long sequences of repeated revisions, and has the scoped
recovery cores supplied by the paid apparatus. Hence
\(\mathsf E(P_\delta)=1\).
At \(\delta=0\), \(z_0\) is absorbing from the declared
initial regime. The recurrent exposure graph contains no
revision-demanding edge: a constant \(z_0\) word needs no
material route change. No graph admitted by the existential
proposal meets the structural test's nontrivial-revision clause, so
\(\mathsf E(P_0)=0\), even though the apparatus's latent
two-route capacity has not changed.

Couple the laws by sharing a rate-\(\delta\) exit clock from
\(z_0\) and taking \(P_0\) to remain at \(z_0\). The path
records differ by \(H\) exactly when the exit clock rings
by \(H\), an event of probability \(1-e^{-\delta H}\).
The event of ever visiting \(z_1\) by \(H\) attains the same
difference of probabilities, proving equality in
\eqref{eq:v9-rare-favorable-tv}. Finite irreducibility and
independent exponential holding times almost surely give infinitely many visits of duration at least \(T\) to \(z_1\) for \(\delta>0\).
Finally, the material generators differ between the two fuel
regimes, so no signature-preserving quotient merges them.
\end{proof}

For any binary estimator \(\widehat E\) of the proposal's
opposite verdicts from an environmental record of length \(H\),
the same two-point testing argument as in Theorem~\ref{thm:v8-rare-exposure} yields
\begin{equation}
 P_0(\widehat E=1)+P_\delta(\widehat E=0)
 \ge e^{-\delta H}.
 \label{eq:v9-rare-favorable-test}
\end{equation}
Theorem~\ref{thm:v8-rare-exposure} and Theorem~\ref{thm:v9-rare-favorable} show that the verdict changes in opposite directions under two natural quantifiers when a previously absent exposure acquires positive flux. They do
not show that every ecological quantifier fails. In
particular, a positive exposure threshold, lifetime window,
or probabilistic reliability requirement changes the rule and
introduces an additional scale that must be independently
defended.

A quantitative observable avoids the discontinuity at zero flux while leaving the choice of scale open. Fix a
material law, a common nonempty class \(\Pi\) of internal
nonanticipatory policies or reaction-gate protocols, a finite
horizon \(H\), and a ledger-measurable success event \(A_H\)
(for example, paid safe return after a declared challenge).
For an exogenous environmental path law \(P\), set
\(V_H(P)=\sup_{\pi\in\Pi}\Pr_{P,\pi}(A_H)\).

\begin{prop}[Finite-horizon reliability is stable]\label{loc:core-physical-2408}
\label{prop:v9-finite-risk-continuity}
If the conditional material dynamics and policy class given an
environmental path are the same under two exogenous path laws
\(P,Q\), then
\begin{equation}
 |V_H(P)-V_H(Q)|\le
 \|P^{[0,H]}-Q^{[0,H]}\|_{\rm TV}.
 \label{eq:v9-risk-tv}
\end{equation}
Thus in the rare-exposure family the maximal finite-horizon
success probabilities differ by at most \(1-e^{-\delta H}\).
The functional is quantitative. Making it a binary $H_{\rm L}$
identity still requires an independently justified threshold,
horizon, boundary, and diagnostic protocol.
\end{prop}
\begin{proof}\label{loc:core-physical-2424}
For each fixed \(\pi\), integrate out the material and gate
randomness conditional on an environmental path \(\omega\).
The resulting \(f_\pi(\omega)=\Pr(A_H\mid\omega,\pi)\)
lies in \([0,1]\) and is common to both laws by premise.
The total-variation bound for bounded test functions gives
\(|\int f_\pi\,dP-\int f_\pi\,dQ|\le\|P-Q\|_{\rm TV}\).
Taking the supremum over the same policy class preserves this
bound in both directions. This is the standard contraction of
total variation under a fixed stochastic kernel, here applied
to a declared paid-return event.
\end{proof}

The exact causal quotient supplies a noncircular way to remove
redundant regime labels. The paired rare-exposure theorems then
show why positive support alone is insufficient to fix an $H_{\rm L}$
ecological quantifier, under either a universal or an existential interpretation. Finite-horizon reliability gives a stable
measurable profile, but using it as a universal criterion for life would require further biological and physical justification.

\subsection{When two constraints require different observation scales}\label{ext:2726}
\label{sec:v9-temporal-scope}

Definition~\ref{def:material-constraint} fixes the observation scale \(\tau_0\) before testing whether an on-board coordinate acts as a constraint. Can a single scale certify all the operative constraints of one apparatus, as a joint test of $H_{\rm L}$ might require? Different time scales already play a central role in organisational closure \citep{orgClosure}. The following finite reaction process shows why a single scale can miss one of two parallel constraints.

\begin{prop}[Disjoint ranges of observation scales for causal constraints]\label{loc:core-physical-2460}
\label{prop:v9-disjoint-scales}
Fix \(0<\varepsilon<1/2\).  There exists one finite-state, positive-rate
material process with two on-board gates \(C_1,C_2\), each of which changes its own process generator under intervention and meets
Definition~\ref{def:material-constraint} at some declared scale, but
there is no single \(\tau_0>0\) at which both gates meet that
definition.  More precisely, for the two competing clocks below with untriggered loss rate
\(\lambda>0\) and maximum process-event rate \(\bar\mu>0\), when
\(\varepsilon<\bar\mu/(\lambda+\bar\mu)\) the admissible range of scales is
\begin{equation}
 \mathcal T(\lambda,\bar\mu;\varepsilon)
 =\left(
 -\frac{\log\bigl(1-\varepsilon(\lambda+\bar\mu)/\bar\mu\bigr)}
        {\lambda+\bar\mu},\,
 -\frac{\log(1-\varepsilon)}{\lambda}
 \right].
 \label{eq:v9-scale-band}
\end{equation}
The two bands can be nonempty and disjoint.  This is a restriction on
the single-scale $H_{\rm L}$ measurement protocol, not a proof that either
gate or the combined apparatus is alive.
\end{prop}
\begin{proof}\label{loc:core-physical-2483}
For each \(i=1,2\), take a gate
\(C_i\in\{0,1,\dagger\}\) and a process bit
\(Y_i\in\{0,1\}\).  Without a revision trigger, each active gate
configuration \(c\in\{0,1\}\) is lost to \(\dagger\) at rate
\(\lambda_i\).  While \(C_i=c\), \(Y_i\) flips at rate
\(\mu_{i,c}>0\). The bit stops flipping once the gate is lost.  The two pairs have independent
clocks.  Diagnostic clamps of \(C_i=0\) and \(C_i=1\) give distinct
generators for \(Y_i\) when
\(\mu_{i,0}\ne\mu_{i,1}\), so the intervention clause holds.
For either selected active \(c\), the gate's untriggered residence
probability is \(e^{-\lambda_i\tau}\).  Hence the persistence clause
holds exactly when
\(\tau\le -\log(1-\varepsilon)/\lambda_i\).

Starting from active \(c\), the first process flip competes with the
first gate-loss event.  Therefore
\[
 \Pr(Y_i\text{ has at least one flip during }[0,\tau]\mid C_i(0)=c)
 =\frac{\mu_{i,c}}{\lambda_i+\mu_{i,c}}
   \bigl(1-e^{-(\lambda_i+\mu_{i,c})\tau}\bigr).
\]
This probability increases strictly with \(\mu_{i,c}\).  The process
clause requires it to exceed \(\varepsilon\) for at least one matched
state, so the largest rate \(\bar\mu_i=\max_c\mu_{i,c}\) determines
its exact lower scale bound.  Solving that inequality gives
\eqref{eq:v9-scale-band}.

For any $0<\varepsilon<1/2$, let the first gate have loss rate $\varepsilon$ and flip rates $2,4$. At time one its residence probability is $e^{-\varepsilon}\ge1-\varepsilon$. The faster flip has probability at least $(4/5)(1-e^{-4})>1/2$. Multiply all three rates by $d=\varepsilon^2/8$ for the second gate. It passes at time $1/d$. At every time $t$ at which the first gate passes, we have $\varepsilon t\le-\log(1-\varepsilon)<1$, so the second gate's flip probability is at most $4dt<\varepsilon/2$. Thus both bands are nonempty and they are disjoint.

For a numerical example, set \(\varepsilon=1/10\).  Let the fast gate
have \(\lambda_1=1\),
\((\mu_{1,0},\mu_{1,1})=(10^3,2\cdot10^3)\), and the slow
gate have \(\lambda_2=10^{-6}\),
\((\mu_{2,0},\mu_{2,1})=(10^{-3},2\cdot10^{-3})\),
in one common time unit.  The fast band's upper endpoint is
\(-\log(0.9)<0.106\).  The slow band's lower endpoint exceeds
\(52\): substituting its rates in \eqref{eq:v9-scale-band} gives
\(-\log(1-0.1(1+10^{-6}/0.002))/(0.002001)>52\).
Both bands are nonempty because their respective lower endpoints
are below their upper endpoints.  They cannot intersect.
\end{proof}

This calculation concerns simultaneous recognition of two causal gates. A test requiring a single qualifying edge can still succeed. When both constraints matter, specify their two observation scales before assessing the organisation.

\subsection{A finite-data limit of the structural revision criterion}\label{ext:2819}
\label{sec:v7-identifiability}

Definition~\ref{def:v6-renewable-continuity} asks whether a paid
return path exists with positive rate.  This makes a mathematical
classification possible when the reaction generator is known, but it
creates an empirical identification problem when the generator must
be inferred from finite observations.  The following result concerns
that identification problem, not the truth of the proposed life
identity $H_{\rm L}$.

\begin{thm}[Finite-time nonidentifiability of renewable revision]\label{loc:core-physical-2539}
\label{thm:v7-identifiability}
There is a finite, nonexplosive, fuel-paid family of physical reaction
systems \((M_\varepsilon)_{\varepsilon\geq0}\) with the same initial
state, declared boundary, recurring challenge graph, diagnostic
damage set, and positive recovery window, such that
\begin{enumerate}
\item \(M_\varepsilon\) satisfies Definition~\ref{def:v6-renewable-continuity} for every \(\varepsilon>0\), while
\(M_0\) fails it;
\item for any parameter-independent protocol \(\pi\) that observes the entire declared dynamical Markov state, chooses challenges and
permitted diagnostic interventions adaptively, and runs its systems
for a combined elapsed time at most \(H<\infty\), the resulting
transcript laws obey
\[
 \bigl\|P^\pi_\varepsilon-P^\pi_0\bigr\|_{\rm TV}
 \leq 1-e^{-\varepsilon H}\leq\varepsilon H.
\]
The protocol may restart independent copies. Observed and unobserved
incubation both count towards \(H\).  Its interventions have the same
state-update and observation laws in both systems, preserve the
reaction list, and leave the unknown restoration intensity zero in
\(M_0\) and at most \(\varepsilon\) in \(M_\varepsilon\).  It neither
supplies external repair nor directly assays the constitutive rate
parameter.  The rate parameter is not itself a coordinate of the
observed dynamical state.
\end{enumerate}
Consequently, any test \(\delta\) of these two classifications has
\[
 P^\pi_0(\delta=1)+P^\pi_\varepsilon(\delta=0)
 \geq e^{-\varepsilon H}.
\]
No fixed finite-time experiment can classify the structural predicate
with uniformly small error over \(\varepsilon\in[0,\varepsilon_0]\)
for any \(\varepsilon_0>0\). A full-state protocol can simulate
the same partial or noisy observation kernel in both systems
before each adaptive decision. The resulting transcript is a
measurable function of the full-state record and common independent
random seeds, so the bound still applies. Zero error is impossible
at finite \(H\).
To make both errors at most \(0<\alpha<1/2\) against a specified
\(\varepsilon>0\), a necessary condition is
\(H\geq\varepsilon^{-1}\log(1/(2\alpha))\).
\end{thm}
\begin{proof}\label{loc:core-physical-2581}
Use a persistent material compartment with route catalyst
\(c\in\{c_0,c_1,\varnothing\}\), reviser inventory
\(u\in\{0,1\}\), ordinary indispensable component
\(h\in\{0,1\}\), and bounded on-board work store
\(e\in\{0,1,2,3\}\).  All reaction channels are inside this
compartment. Only passive fuel and feedstock cross its boundary.
Regimes \(z_0,z_1\) alternate.  In regime \(z_i\), only the
aligned route \(c_i\), with \(h=1\), can harvest fuel and charge the store from \(e=1\) to \(e=2\) or from \(e=2\) to \(e=3\) at a positive rate.
The mismatched route has no
declared uptake channel.  With \(u=1,e=2,h=1\), an internally
enabled positive-rate switch changes \(c_i\) into \(c_{1-i}\),
debits one reviser packet and one stored work unit, and changes the
intervention-measured reaction generator at fixed regime.  The
reviser is needed for the next switch, not for current aligned
uptake.  When \(u=0,e=2\), a restoration reaction consumes passive
feedstock and one stored work unit to rebuild \(u=1\), at rate
\(\varepsilon\). It is the only reaction whose rate differs across
the family.  Positive-rate paid reactions repair \(h=0\) or replace
\(c=\varnothing\) with the current aligned catalyst when \(e=2\),
using one work unit.  Every work debit is replenished only by the
aligned route's fuel uptake. Waste and consumed material are exported.
Treat the compartment as the fixed carrier. Any extra expendable indispensable stock would need its own diagnostic. Use $\tau_0=1$, tolerance $1/4$, aligned uptake rate four from two to three and a switch rate $0<\omega<-\log(.75)$ independent of $\varepsilon$. Starting at level two with the other stocks intact, aligned uptake before switching by unit time has probability $4(1-e^{-4-\omega})/(4+\omega)>1/2$. In the mismatched mode no uptake is possible without switching, whose probability is less than $1/4$. The absence of a switch proposal alone gives persistence greater than $.75$ for either mode.

Declare the common safe region to contain states of the intact compartment
with \(e\geq1\), including temporarily mismatched routes and damaged
components. Before checking repair, fix the same candidate singleton
\(D_i=\{(c_i,1,1,2)\}\) throughout the family, in the order
\((c,u,h,e)\). Uptake and the required switch are enabled there.
The ordinary repair test covers every predeclared diagnostic,
including removal of \(u\). Each diagnostic makes one of the changes
\(u:1\to0\), \(h:1\to0\), \(c_i\to\varnothing\), or
\(e:2\to1\), leaving the compartment intact.  Catalyst removal
\(c_i\to\varnothing\) is an external diagnostic intervention, not
an intrinsic reaction that could bypass the reviser-consuming
challenge switch. For \(\varepsilon>0\), every diagnostic has
an internal, paid, safe return. Restore the removed component at
cost one and recharge from aligned fuel. For the reserve diagnostic
alone, recharging suffices. Thus \(\overline C_{z_i}=D_i\),
and we may take \(C_{z_i}=D_i\). Each recurring revision edge has the safe path
``switch, recharge, restore, recharge'' from one core to the next.
All its rates are positive.  Such finite paths have positive probability of completion within any fixed positive recovery window and leave the same material lineage ready for the next edge.
At \(\varepsilon=0\), diagnostic removal of \(u\) has no repair
route, so \(\overline C_{z_i}=\varnothing\). Even a test starting
at the intact candidate cannot restore \(u\) after the first
required switch. The two systems therefore have opposite
classifications under the same predeclared scope.

Couple \(M_0\) and \(M_\varepsilon\) using identical initial
states, challenge choices, parameter-independent intervention and
observation kernels, and random clocks for every common reaction.
Use an independent Poisson proposal clock
of rate \(\varepsilon\) for restoration in
\(M_\varepsilon\), accepting proposals only when its physical guard
is enabled.  Until an accepted proposal the two physical states,
observations, and hence adaptive choices coincide.  The probability
of any proposal during total elapsed system time \(H\), summed
across copies and including unobserved incubation, is at most
\(1-e^{-\varepsilon H}\).  The coupling inequality gives the
total-variation bound, including across restarted copies.  For any
test event \(A=\{\delta=1\}\),
\(P_0^\pi(A)+P_\varepsilon^\pi(A^c)
=1-(P_\varepsilon^\pi(A)-P_0^\pi(A))
\geq1-\|P_\varepsilon^\pi-P_0^\pi\|_{\rm TV}\).
The remaining statements follow by taking
\(\varepsilon\downarrow0\) and rearranging
\(2\alpha\geq e^{-\varepsilon H}\).
\end{proof}

For $H_{\rm L}$, the standard coupling bound has a direct implication. A finite series of failed recoveries cannot establish that a required rate is exactly zero. Ruling out positive reachability therefore requires independent evidence that every candidate path is blocked. Alternatively, one can specify a minimum rate or completion probability in advance. This would change the structural criterion.

\subsection{Switching without feedback}\label{ext:2954}
\label{sec:v9-blind-switch}

The scoped $H_{\rm L}$ predicate requires the existence of finite paths with positive probability.  It does
not itself require that a revision be selected by information about the
new environment, or that its success probability be appreciable.  The
following fixed-scope construction separates these assertions without
changing the ecological test after observing the outcome.

\begin{prop}[Blind paid switching passes the positive-path test]\label{loc:core-physical-2672}
\label{prop:v9-blind-switch}
One can fix a single boundary, diagnostic set, constraint scale, constraint tolerance \(0<\varepsilon_c<1/2\), two-regime recurring
challenge graph, and recovery window \(T>0\),
and construct a family of finite, internally funded, lineage-preserving reaction processes
\((M_\omega)_{0\le\omega\le\omega_*}\), where
\(\omega_*=-\log(1-\varepsilon_c)/\tau_0>0\),
differing only in one blind internal
switching rate \(\omega\), such that
\(M_\omega\) satisfies
Definition~\ref{def:v6-renewable-continuity} for every
\(0<\omega\le\omega_*\), whereas \(M_0\) fails.  The switch uses no sensor and
has a rate independent of the environmental regime.  For any finite
observation horizon \(H\), the full material-and-environment path
laws can be coupled to satisfy
\begin{equation}
 \bigl\|P^H_\omega-P^H_0\bigr\|_{\rm TV}
 \le 1-e^{-\omega H}\le\omega H.
 \label{eq:v9-blind-switch-tv}
\end{equation}
Consequently, the current scoped structural predicate alone entails
neither informed switching nor a uniform positive lower bound on
finite-time recovery probability across this family.
\end{prop}
\begin{proof}\label{loc:core-physical-2697}
Fix regimes \(z\in\{0,1\}\) with both directed challenge edges
recurrent.  Let the on-board state have route
\(c\in\{0,1,\varnothing\}\), two retained mutually repairing
components \(h,s\in\{0,1\}\), work store
\(e\in\{1,2,3\}\), and a process bit \(Y\in\{0,1\}\).
Passive fuel and feedstock enter the boundary. Spent packets leave.
The safe set has \(e\ge1\) and \(h+s\ge1\), so the
single-component diagnostic states below are safe.  In regime
\(z\), the aligned state \(c=z,h=1\) enables fuel-paid
recharge \(e:1\to2\) and \(2\to3\) at fixed positive rates.
It also enables a fuel-consuming, waste-producing process event
\(Y\mapsto1-Y\) at rate \(\nu>0\), with no on-board work-store
change. Its imported exergy and dissipated output are recorded in
the physical transaction ledger.  Mismatched \(c\) enables neither
uptake nor that process
event.  Thus clamping \(c=0\) versus \(c=1\) at fixed \(z\)
changes the measured process generator.

At \(e\ge2,s=1,c\in\{0,1\}\), the sole internally enabled
route-changing reaction is \(c\mapsto1-c\), with work debit
\(e\mapsto e-1\), at rate \(\omega\).  Its clock is independent of
\(z\) and of observations. \(s\) is not consumed.  At \(e=2\),
if only one component is damaged, the other rebuilds it,
debiting one work unit.  With \(c=\varnothing\), retained \(h\)
can build either route \(c=0\) or \(c=1\) at positive rates,
again debiting one work unit. Neither choice uses a regime sensor.
The route-removal state is reached only by the declared diagnostic
intervention, not by an internal shortcut from a mismatched active
route.  These finite channels and the environmental law are held
fixed as \(\omega\) varies.

Set \(C_z=\{(c=z,h=s=1,e=2,Y=y):y\in\{0,1\}\}\).
At each core state predeclare four sublethal diagnostics: remove
\(h\), remove \(s\), remove \(c\), or lower \(e\) to \(1\),
one at a time.  The remaining component repairs \(h\) or \(s\)
with stored work. Either route can be rebuilt from
\(c=\varnothing\) and the aligned outcome can occur with positive probability even without sensing. A low store is recharged by aligned uptake.  Each
work-paid repair is followed, where needed, by aligned recharge
back to \(e=2\).  At least one retained organisational component
supports every intermediate state, so these are same-lineage
return paths.  For every \(0<\omega\le\omega_*\), the eligible
active region contains \(C_z\) and is unchanged across that
positive interval.

Hold the environmental regime fixed during the constraint assay, as
Definition~\ref{def:material-constraint} requires.  Start with the intact stocks of \(C_z\) and either route,
keeping the other coordinates matched. In both cases the untriggered residence
probability of \(c\) through \(\tau_0\) is
\(e^{-\omega\tau_0}\ge1-\varepsilon_c\): before its first
switch the store never falls below \(2\).  With the aligned route, the probability of at
least one \(Y\)-flip before a route switch and before \(\tau_0\)
is \(\nu(1-e^{-(\nu+\omega)\tau_0})/(\nu+\omega)\).
Choose \(\nu\) large enough for this to exceed
\(\varepsilon_c\) at \(\omega=\omega_*\). It then exceeds it
throughout the interval.  The route is therefore a material
constraint under the fixed \((\tau_0,\varepsilon_c)\) assay.

At a challenge \(z\to1-z\), the old route cannot harvest.  For
\(0<\omega\le\omega_*\), there is positive probability that the
paid blind switch happens before \(T\), followed by positive-rate
uptake returning to \(C_{1-z}\).  The lossless reviser remains
available for each subsequent edge.  All required diagnostic return
paths also exist.  These paths verify the three clauses of
Definition~\ref{def:v6-renewable-continuity} for every core state.
At \(\omega=0\), no internal route-changing channel is enabled, so
the required revision edge cannot reach its target core.

Couple all common reaction and environmental clocks identically, and
add one independent Poisson proposal clock of rate \(\omega\) for
the switching channel of \(M_\omega\).  The two full paths agree
until its first proposal.  The probability of a proposal by \(H\)
is \(1-e^{-\omega H}\), proving \eqref{eq:v9-blind-switch-tv} by
the coupling inequality.  Finite-window switch and recovery
probabilities tend to zero with \(\omega\) under this construction,
while the positive-path verdict remains true for every
\(0<\omega\le\omega_*\).
\end{proof}

\begin{cor}[Rate-support invariance of the finite structural test]\label{loc:core-physical-2777}
\label{cor:v9-rate-support}
Within the finite-rate continuous-time class of Proposition~\ref{prop:v6-life-fixed-point}, fix the scope record, physical work
transactions, diagnostic perturbations, intervention-tested
constraint status, the calibrated role, lineage and revision marks entering the return test, and eligible active regions.  Varying the reaction rates while preserving the set of enabled positive-rate channels leaves both the greatest fixed point and the $H_{\rm L}$ verdict unchanged for this scope.  In particular, that binary verdict
cannot supply a uniform nonzero lower bound on finite-window return
probability across the same positive-rate support.
\end{cor}
\begin{proof}\label{loc:core-physical-2789}
For every \(T>0\), a finite legal path of a finite-rate,
nonexplosive jump process has positive probability of completion
within \(T\) exactly when its channels have positive rates and its
guards, work ledger, and safe-set conditions permit it.  Thus the
paid reachability relation used by the scoped fixed-point operator is
identical for both rate choices.  The operator and its greatest
fixed point are identical.  Proposition~\ref{prop:v9-blind-switch}
provides a sequence of positive-rate choices whose finite-window
return probabilities tend to zero.
\end{proof}

The example of blind switching does not by itself refute $H_{\rm L}$ because a
blindly varying, self-maintaining organisation might be treated as
primitive life under an independently defended criterion.  It does show that a structural capacity for revision alone guarantees neither reliable adaptation nor agency.  A minimum success
probability, sensing requirement or selection condition would impose
a substantive restriction beyond the positive-path clauses of $H_{\rm L}$.
Those clauses alone imply none of these conditions.

\paragraph{Boundary cases and the reach of the life claim.}
The basal test, the test of $H_{\rm L}$ and the test for a handoff ask distinct questions. In a protocell, membrane growth and catalysis alone cannot show whether the system can repair and revise a constraint. A vesicle assembled or repaired entirely by an experimenter provides no evidence for those internal channels. An autocatalytic network may reconstruct a catalyst without revising any constraint. Conversely, an artificial apparatus that funds its own repair and repeated revisions may pass the revision test while its basal status remains open.

The boundary matters as well. A dormant spore may retain its organisation and a germination route even when active uptake pauses. The mother cell and the daughter spore require separate identity claims. Likewise, the living status of an infected cell does not establish that an isolated virion is an autonomous living individual. The infected-cell composite requires its own boundary. Sterility alone does not end an individual's life. The physical results on revision leave $H_{\rm L}$ as a hypothesis to test, without using it to define life.

\subsection{A two-sided separation between hereditary life in compartments and renewable revision}\label{ext:3125}
\label{sec:v9-hl-core-separation}

The decidability of the operational predicate does not settle $H_{\rm L}$. We test necessity and sufficiency against an independent benchmark. Let \(\mathsf D\) denote a lineage of individually bounded
chemical compartments that internally pays for work uptake and
ordinary repair,
copies a material template into compartmentalised daughters with
heritable variation, and admits differential descendant production
between template types in the same niche. The benchmark asks for a
parameter region with a positive probability of establishing a descendant lineage. It
does not stipulate any change of the work-uptake or repair constraint.
The benchmark separates metabolism, a boundary and a template. The same three roles occur in the chemoton model discussed by \citet{histReplicator}. Heritable variation between template types is a further premise here. For the broader question of evolutionary transitions, see \citet{histTransitions}.
The emphasis on capacity is consistent with Gerald Joyce's account of the NASA working definition in his interview with \citet{histJoyce}. We use the benchmark as one possible comparison. Neither its particular network nor its criterion of establishment is implied by these sources.

\begin{thm}[Boundary-sensitive separation from hereditary life]\label{loc:core-physical-2847}
\label{thm:v9-hl-heredity-separation}
For a fixed two-regime recurrent challenge graph \(G\), declare
the $H_{\rm L}$ boundary to be one focal compartment and any selected
same-ancestry continuation through its local environmental edge.
Let \(\mathsf D\) assess the branching descendant forest across
independent local niches. There are
finite-type, fuel-paid stochastic reaction systems in
\(\mathsf D\) that fail Definition~\ref{def:v6-renewable-continuity}. There are also finite-type,
fuel-paid stochastic reaction systems satisfying that definition
under the same two-regime graph and an individual material boundary
that fail \(\mathsf D\). Thus neither formal property implies
the other under these stated levels of organisation without an
additional bridge premise connecting them.
The conclusion is relative to \(\mathsf D\) and the predeclared
individual-boundary scope. It does not, by itself, empirically classify any natural
organism or settle $H_{\rm L}$ as an identity with all biological life.
\end{thm}
\begin{proof}\label{loc:core-physical-2866}
For the first direction, use compartments with material state
\((g,e,m,a)\), where \(g\in\{0,1\}\) is a copied template,
\(e\in\{0,1\}\) is a work packet, \(m\in\{0,1\}\)
is membrane integrity, and \(a\in\{0,1\}\) records an
on-board active catalyst. In the favourable regime \(z=0\),
\(a=1\) enables an uptake channel
\((g,0,m,1)\to(g,1,m,1)\), paid by high-potential feedstock,
at rate \(u>0\). The external local regime enters
\(z=1\) from \(z=0\) at hazard \(\rho>0\), remains there
for at least the declared recovery window \(T\), and then returns to \(z=0\) after an additional exponential holding time of rate
\(\kappa>0\). These local regime
processes are independent across daughter niches. Entry into \(z=1\)
irreversibly disables the parent. That regime has no uptake or
ordinary-repair route for this organisation. A damaged,
charged compartment repairs internally via
\((g,1,0,1)\to(g,0,1,1)\) with passive membrane feedstock and
the charged work packet, at rate \(r>0\). Damage and irreversible
loss occur at finite rates \(d,\delta>0\), in addition to the
hostile-entry loss \(\rho\). A charged intact parent
buds, using passive daughter feedstock and one work packet, via
\[
 (g,1,1,1)\longrightarrow (g,0,1,1)+(g',0,1,1)
 \quad\text{at rate }b_g q_{gg'},
 \qquad \sum_{g'}q_{gg'}=1,
\]
where the work packet and imported passive feedstock pay for
the daughter's template, membrane, and active catalyst. Put
\(q_{00}=q_{11}=q\in(1/2,1)\),
\(q_{01}=q_{10}=1-q\), and \(b_1>b_0>0\). Each daughter is
born into its own initially favourable local niche with independent
regime, fuel, and reaction clocks. This ecological premise is fixed
independently of the $H_{\rm L}$ verdict. The channels form a finite set of reaction rules for bounded individual compartments. Imported fuel and passive material
are explicitly charged to the work and material ledger. For
\(u,b_1\) sufficiently large compared with \(d+\delta+\rho\), a
two-state branching process counting only faithful type-1 daughters provides a lower bound and has mean offspring number greater than one. Treat damage as death, put
\(\Delta=d+\delta+\rho\), and obtain from a charged parent
\[
 M_1=q_{11}\frac{b_1(u+\Delta)}
                 {\Delta(b_1+u+\Delta)}.
\]
The daughter starts uncharged, so an additional initial-uptake
factor \(u /(u+\Delta)\) must be included. The conservative process then gives a mean number of faithful type-\(g\) offspring of
\(\widetilde M_g=q ub_g/
  [\Delta(b_g+u+\Delta)]\), which is strictly increasing
in \(b_g\) and exceeds one for \(g=1\) when \(u,b_1\)
are sufficiently large. For example, \(q=9/10\),
\(u=b_1=10\), \(b_0=1\), and
\(d=\delta=\rho=1/3\), so \(\Delta=1\), give
\(\widetilde M_1=30/7>1\) and
\(\widetilde M_0=3/4<1\).
In the conservative process an uncharged parent completes another
cycle with probability $c=ub_1/[(u+\Delta)(b_1+\Delta)]$.
Even a mutant birth leaves that parent uncharged. Thus its generating
function $f$ for the number of faithful daughters satisfies
$f(s)=1-c+c(1-q+qs)f(s)$, giving
$f(s)=1/[1+\widetilde M_1(1-s)]$. With independent daughter
niches the extinction probability is the least fixed point,
$7/30$ in this example. The full model therefore has establishment
probability at least $23/30$ from a type-1 daughter. We can also compare the actual faithful means with repair. Damage occurs only while intact. Write $\lambda=\delta+\rho$, $U=u/(u+\lambda)$, $R=r/(r+\lambda)$ and $a'=u/(u+d+\lambda-dUR)$. If $X$ and $Y$ are the mean numbers of faithful daughters from intact uncharged and charged parents respectively, conditioning on the next jump gives
\[
 X=a'Y,\qquad (b_g+d+\lambda)Y=b_g(q+X)+dRX .
\]
Indeed, damage while uncharged requires uptake followed by repair before return, whereas damage while charged requires only repair. Thus
\[
 X=\frac{a'b_gq}{d+\lambda-a'dR+(1-a')b_g}.
\]
It is strictly increasing in $b_g$ since $a',R<1$ and $\lambda>0$. The loss clock guarantees a finite mean lifetime. Total birth intensity is bounded by the largest individual budding rate times population size, excluding explosion by comparison with the linear birth process. The template is inherited with variation and the two types have different reproductive means. Together with internal uptake and repair this verifies \(\mathsf D\).

The catalyst is a material constraint rather than an environmental
label: with the remaining coordinates matched at
\((e,m)=(0,1)\) in \(z=0\), a diagnostic clamp of
\(a=1\) versus \(a=0\) changes the generator of
\(Y=(e,m)\), since the former has an uptake channel of rate
\(u\) and the latter does not. For a concrete declared scale and
tolerance, fix \(\tau_0=1/10\) and
\(\varepsilon=1/4\) in the preceding rate example.
Without a revision trigger, \(a\) changes only if the compartment
is lost, so each selected catalyst configuration persists with
probability at least \(e^{-\Delta\tau_0}=e^{-1/10}>3/4\).
At the matched state \((e,m)=(0,1)\), the probability of an uptake
event before a competing adverse event and before \(\tau_0\) is
at least
\(\frac{10}{11}(1-e^{-11/10})>1/4\), so the probability that the process coordinate changes exceeds the declared tolerance. This meets Definition~\ref{def:material-constraint} for the incumbent mode \(c_0=a=1\).
Nevertheless the recurrent edge \(0\to1\) disables the
incumbent uptake and repair route, so \(E_{\rm rev}\ne\varnothing\).
There is no internally paid return to an eligible active core in
\(z=1\): its eligible active set is empty. The parent dies on
entry despite the positive survival probability of its descendants
in independent niches. Selecting a daughter that remains in
\(z=0\) cannot supply a required return to \(C_1\) for the
focal \(0\to1\) test. Thus Definition~\ref{def:v6-renewable-continuity} fails at a genuine
revision-demanding edge, and
\(\mathsf D\not\Rightarrow\mathrm{SRC}_G\).

For the reverse direction, take a single bounded fuel-paid reactor
from the vector-resource class of Theorem~\ref{thm:renewable},
with two material catalytic modes \(c_0,c_1\). For example, set
\(E=3,\rho=1,\mu=0,H=2,g=1,Q=3,d=1,U=r=1,a=b=1\)
for one maintenance and one reviser coordinate. All startup and
renewal inequalities of that theorem hold. Mode \(c_z\) has an
uptake and repair route in regime \(z\), but not in the other
regime. Its on-board gate uses one unit of work and one active reviser unit to install the new mode. The compatible operation restores
work, maintenance, and the reviser from fuel and passive feedstock.
Set \(C_z\) to the resulting charged core state with mode \(c_z\).
In work, maintenance and reviser coordinates this is $(3,2,1)$ after the insult. The switch leaves $(2,2,0)$. Each aligned operation takes four fuel units and adds one of each resource up to its cap, with at least one unit of waste in the common work equivalents. Two such operations and a unit maintenance insult restore $(3,2,1)$. A diagnostic removing one work unit can be repaired by the same schedule. Keep the same compartment, gate and material sites throughout, with passive
ports and no external builder. A phase bit marks the second packet for
wear. Give the mismatch gate rate one and aligned transactions rate ten.
Over $1/10$ time unit either mode persists with probability at least
$e^{-1/10}>3/4$. With the mode clamped at the charged core, a mismatch
disables uptake. Under alignment the first packet changes the maintenance
stock by that time with probability $1-e^{-1}>1/4$.
Declare sublethal diagnostics that remove one maintenance or
reviser unit, or put the route in the wrong mode. From the core,
the first two return by the theorem's compatible repair and
regeneration channels, while the wrong mode returns through the
paid internal gate followed by recharge. Each diagnostic leaves
positive indispensable maintenance and enough stored work for its
return. Realise these finite operations as positive-rate physical
channels: each listed safe paid path then completes with positive
probability within any \(T>0\), and the capacity to switch is
restored on return. The reactor therefore satisfies Definition~\ref{def:v6-renewable-continuity}.
It has no template-copying channel, no daughter compartment, and
no heritable variation. Hence it fails \(\mathsf D\).
\end{proof}

The first construction illustrates the distinction between an individual and a branching lineage. A biological life identity must justify its level
of organisation independently. Assigning $H_{\rm L}$ to the entire
descendant forest with asynchronous local environments is a
different scope and requires a separate definition and test.
The example does not exclude physical effects of genotype changes on constraints. In particular, its template changes the measured budding rate. The narrower point is that $H_{\rm L}$'s specifically
\emph{revision-demanding work/repair edge} has no viable return
for an individual, even while the compartment lineage has paid
reproduction and heritable selection.
Conversely, an artificial origin alone does not disqualify an apparatus from a generalised conception of life. The second example establishes only that SRC does not imply the stated criterion for chemical heredity. $H_{\rm L}$ as
an all-and-only-life identity therefore needs an independent
constitutive bridge or biological evidence beyond these dynamics.

\begin{cor}[Recurrent protected dormancy separates heredity from active recovery]\label{loc:core-physical-3004}
\label{cor:v9-hl-dormancy-separation}
There is a two-regime hereditary-compartment process in
\(\mathsf D\) with positive probability of an unbounded descendant
lineage across recurrent favourable and hostile epochs, for which
\(E_{\rm rev}\ne\varnothing\) but Definition~\ref{def:v6-renewable-continuity} still fails at that full
ecological graph. The hostile regime has protected, internally
formed dormant compartments but no eligible \emph{active}
recovery core.
\end{cor}
\begin{proof}\label{loc:core-physical-3015}
Run the preceding templated budding process during common
deterministic favourable epochs of fixed duration \(L_0>T\),
with independent local fuel, passive feedstock, and reaction clocks
for each compartment and internally paid formation of a protective
shell around each daughter. In a common hostile epoch of fixed
duration \(L_1>T\), remove all work-uptake and ordinary-repair
channels, leave each protective shell subject only to a finite
degradation hazard \(h>0\), and allow an internal fuel-paid
germination, work-recharge, and maturation path when the favourable
regime returns. Thus each
shell survives the hostile epoch with probability
\(\exp(-hL_1)>0\). Fix a startup interval \(S\in(0,L_0/2)\).
All rates, durations, and the epoch schedule are set before
classification. Sample only active parents in the same standardised
charged, intact, mature state \((e,m,a)=(1,1,1)\) just after
startup time \(S\) in each favourable epoch. Consider the event that one such
parent makes two intact daughter shells before the next hostile
epoch and both daughters germinate, recharge, and mature during
the next favourable epoch's startup interval and are in that
same standardised state at its end \(S\). A finite paid reaction path for
this event has \(k\) constructive steps. Extend the model with finite material maturation states whose reaction guards enforce
the order of budding, shell completion, germination, recharge,
and maturation. These
guards and their passive precursors are declared before the $H_{\rm L}$
test.
The material maturation guard prevents a daughter from budding again before the census at $S$. Use separate local clocks for the two daughters and allocate waiting intervals within each local programme, allowing concurrent maturation. A common environmental cue releases the budding channel at the census.
Reserve part of each bud's packet for its shell and recharge the parent before the second bud. The retained shell transduces passive fuel for germination and maturation, with a separate charge for the sampled reserve.
Allocate each step a positive waiting allowance \(\ell_j\), with the production
allowances totalling less than \(L_0-S\) and the startup
allowances totalling less than \(S\). At step \(j\), let its
desired channel have rate at least \(\lambda_j>0\) and all
competing events that would spoil this path have total rate at
most \(D_j<\infty\), uniformly over the two genotypes. Include all
disruptions up to completion of maturation in these races.
Let \(\Gamma\) bound the total rate of exits from each daughter's
charged, intact, mature state until the fixed census at \(S\).
Include nonfatal membrane damage and any loss of charge as well as death.
Shells remain protected before the hostile interval. After each daughter
completes maturation, requiring no such exit for at most \(S\) more
time units costs a factor of at least \(e^{-\Gamma S}\).
Exponential-clock competition and independent shell survival therefore
give the following bound on \(p\), the minimum of the two parental types' pair-event probabilities at the census
\[
 p\ \ge\ e^{-2hL_1-2\Gamma S}
 \prod_{j=1}^{k}
 \frac{\lambda_j}{\lambda_j+D_j}
 \left(1-e^{-(\lambda_j+D_j)\ell_j}\right).
\]
Choose the rates for uptake, budding by each genotype, shell formation, germination, recharge and maturation so that the required
\(\lambda_j\) grow while \(b_1>b_0\). Keep off-path \(D_j\)
bounded through those material guards and fixed competing rates,
and choose finite positive \(h,\Gamma\) sufficiently small by making all post-maturation exit hazards small, including the damage rate.
As $h,\Gamma$ tend to zero with $\lambda_j\to\infty$ for all intended steps and fixed positive allowances, the displayed right-hand side tends
to one, so some finite physical rates give \(p>1/2\) uniformly
over both genotypes at the standardised sampling state. This construction establishes existence for the specified channels. It does not derive those channels from generic chemistry. Using independent local reaction clocks, we can bound the number of descendants at epoch boundaries from below by coupling to an offspring law with two daughters with probability \(p\) and none otherwise. Given actual conditional success probability $p_{\rm act}\ge p$, retain a successful pair with probability $p/p_{\rm act}$ using independent auxiliary draws across families. The offspring law has mean
\(2p>1\), so the standard branching fixed point gives a positive probability of establishing a descendant lineage. To compare the genotypes, count daughters of either type in the two-bud programme, stopping production after two buds and keeping all other rates common. Couple each charged budding attempt with the same unit exponential draw divided by the respective rates and common adverse clocks. If the slower parent buds before damage or loss, so does the faster one. When damage wins in both copies, use identical repair and recharge waits before retrying. If only the faster parent buds, it has already finished that step before the slower one's next attempt. Use fresh shared clocks at the start of each subsequent stage, including shell formation. Thus whenever the slower parent completes a given shell, the faster one completes its counterpart no later. Completed shells are protected until the common hostile epoch and have identical subsequent clocks. With positive probability the production deadline falls strictly between the two completion times, with both daughters of the faster parent subsequently qualifying. Template copying, variation,
and genotype-dependent budding retain the \(\mathsf D\) clauses.

On the favourable-to-hostile edge, the incumbent active route has
no work uptake or repair in the new regime, so it is an
\(E_{\rm rev}\) edge. No state in the hostile regime meets the
eligible \emph{active} requirement of both work uptake and ordinary
repair, hence \(\overline C_1=\varnothing\) and no nonempty
\(C_1\) exists. Protected dormancy preserves ancestry over the
finite hostile epoch but does not supply an active core there.
The extension for a \emph{dormant starting state} begins its
active challenge graph after favourable return. It does not certify
this predeclared graph containing recurrent hostile epochs.
\end{proof}

The corollary assumes that the hostile regime lasts a finite time and that the compartment has internal channels for shell formation and germination. It gives no general guarantee of spore viability. A version of $H_{\rm L}$ that counted protected dormancy throughout recurrent challenges would be a different hypothesis.

\begin{prop}[No kinetic reliability follows from positive-rate $H_{\rm L}$]\label{loc:core-physical-3096}
\label{prop:v9-hl-rate-degeneracy}
Fix a finite-state continuous-time Markov reaction system with finite
jump rates, its boundary and all scope declarations
in Definition~\ref{def:v6-renewable-continuity}. Suppose every safe
recovery path for one required challenge contains at least one event
from a distinguished set \(R\) of internally paid revision channels.
Multiply the rates of channels in \(R\) by \(0<\eta\le1\), leaving
their guards, work transactions, all other rates, and the declared
safe and eligible sets fixed. Assume the material-constraint
intervention criterion continues to identify the same modes under
this scaling, with the calibrated role, lineage and revision marks in the test unchanged. Assume the total unscaled \(R\)-rate
before recovery is at most \(\Lambda_R<\infty\). If the
original system satisfies the structural criterion, then so does
the rescaled system for every \(0<\eta\le1\), while its probability of recovering from
that challenge within the fixed window \(T\) obeys
\[
 \Pr_\eta(\mathrm{recover\ by\ }T)
 \le 1-\exp(-\eta\Lambda_R T)
 \le \eta\Lambda_R T.
\]
If every recovery path requires at least \(k\) events from \(R\),
the upper bound sharpens to the upper tail of a
\(\operatorname{Poisson}(\eta\Lambda_R T)\) variable at \(k\).
Therefore the structural $H_{\rm L}$ predicate alone entails no positive
uniform finite-window recovery probability.
\end{prop}
\begin{proof}\label{loc:core-physical-3123}
For \(\eta>0\), every listed channel remains positive exactly
where it was positive before, so all finite paid safe reachability
relations and recovery cores are unchanged. Dominate the
distinguished event process by a Poisson clock of rate
\(\eta\Lambda_R\). For $\Lambda_R>0$ at state $x$ assign a proposal to channel $c\in R$ with probability $q_c(x)/\Lambda_R$ for its unscaled guarded rate $q_c(x)$, leaving a null proposal with the residual probability. For $\Lambda_R=0$ no such event can occur. Recovery implies at least one accepted
distinguished event, and hence at least one proposal before \(T\).
The Poisson zero-count probability is
\(\exp(-\eta\Lambda_R T)\). The \(k\)-event version follows
from the same domination. The bound tends to zero as
\(\eta\downarrow0\), although the structural classification is
constant for every positive \(\eta\).
\end{proof}

The bound quantifies the distinction between structural capacity and survival. It does not select a reliability threshold for $H_{\rm L}$. Any such threshold, time scale derived from the process or alternative criterion of living status needs an independent justification.

\subsection{Conditional capacity before ecological exposure}\label{ext:3441}
\label{sec:v10-hl-capability}

A positive path under one protocol does not settle a context-independent identity for life. Three quantities can be measured separately. We first specify the organisation and its conditional capabilities, then the natural distribution of exposure, and finally the resulting distribution of returns. Whether a binary function of those capabilities identifies precisely the living systems is an independent hypothesis.

For a traced focal seed, retain the set of all minimal connected
material supports when symmetry prevents a unique choice, as in
Proposition~\ref{prop:v7-no-canonical-boundary}.  For each candidate
boundary \(B\), fix a finite set \(\mathcal U_B\) of physically
specified environmental and diagnostic protocols before observing
returns.  A protocol records reservoir conditions, intervention
timing, a finite observation window \(T_u\), and physical failure
states \(F_u\).  It may contain a hostile interval followed by a
favourable restart interval.  For each operative material constraint
\(j\), retain its independently measured valid assay scales
\(I_j\) rather than forcing one common \(\tau_0\).  The return core
\(C_u\) is registered from work, component, and revision-guard
measurements, including restored capacity for the next demanded
revision, before observing whether return occurs.  These choices
are inputs to the assay, not outputs optimised for a life verdict.

\begin{definition}[Kernel for the probability of funded return]\label{loc:core-physical-3165}
\label{def:v10-capability-kernel}
Assume the protocol, first-entry events and stopped-state laws are measurable.
For an initial state \(x\) and a declared protocol \(u\), augment the
physical state with marks for completed required revisions, work
transactions, and descendant support.  Let \(\tau_{C_u}\) be first
entry into \(C_u\) \emph{after} the protocol's challenge, with every
required mark and restored revision capacity, and let \(\tau_{F_u}\)
be first irreversible organisational failure.  For measurable
\(A\subseteq C_u\), define the subprobability kernel
\[
 K_{B,u}(x,A)=\Pr_x^u\{X_{\tau_{C_u}}\in A,
       \ \tau_{C_u}\le T_u,\ \tau_{C_u}<\tau_{F_u}\}.
 \tag{\thesection-L1}\label{eq:v10-capability-kernel}
\]
The event uses only the system's own paid channels and the same
descendant-supported lineage.  Protected dormant states may be
traversed without active uptake. A later endogenous funded restart
must reach the registered active core.  The family \(K_B=(K_{B,u})
_{u\in\mathcal U_B}\), with the scale sets \((I_j)_j\), is a
conditional capability profile.  Natural exposure probabilities are
recorded separately as a law \(P\) on protocols.
\end{definition}

For a finite sequence of challenges, multiply the corresponding
sub-Markov kernels, retaining the full stopped state at the actual return, including phase, any hidden budget, lineage and every other future dependency. If necessary, retain the whole stopped history, including any wait before the next challenge. Use the actual conditional law of the next protocol given this record as the next kernel.
This records the probability of completing the whole sequence,
including depletion and regeneration of the reviser, without
assuming independence of successive returns.  A distribution over
actual environmental histories can then be applied to this fixed
conditional profile.  Adding a rare regime changes that distribution.
It does not alter the conditional result of a protocol already in
\(\mathcal U_B\).

\begin{prop}[Finite-horizon continuity and competition between revision and failure]\label{loc:core-physical-3198}
\label{prop:v10-capability-continuity}
Fix a finite augmented reaction state space, a finite set of protocols,
the candidate boundaries, marks, return cores, failure sets, and
finite windows independently of the rates being varied.  Use homogeneous protocols or fixed finite segments with fixed intervention maps. If the
guarded marked generator entries vary continuously with a parameter, every
quantity \(K_{B,u}(x,A)\) varies continuously with it.  If
\(h_B(u)=K_{B,u}(x,C_u)\in[0,1]\), its realised one-challenge
return probability \(R_B(P)=\int h_B(u)P(du)\) satisfies
\[
 |R_B(P)-R_B(P')|\le\|P-P'\|_{\rm TV}.
 \tag{\thesection-L2}\label{eq:v10-exposure-bound}
\]
After a challenge, suppose required revision occurs at rate \(r\)
and irreversible organisational failure at rate \(f>0\).  If a
revision immediately completes paid return, then
\[
 q_T(r,f)=\frac{r}{r+f}\bigl(1-e^{-(r+f)T}\bigr),\qquad
 q_\infty(r,f)=\frac{r}{r+f}.
 \tag{\thesection-L3}\label{eq:v10-failure-race}
\]
If the post-revision funded return instead succeeds within remaining
time \(s\) with probability \(g(s)\), its exact probability by \(T\)
is \(\int_0^T r e^{-(r+f)t}g(T-t)\,dt\).  These probabilities tend
to zero as \(r\downarrow0\). No externally chosen reliability cutoff
is implied.
\end{prop}
\begin{proof}\label{loc:core-physical-3225}
Make successful marked return and physical failure absorbing in the
finite augmented chain.  On the remaining states let \(Q_u\) be the
subgenerator and \(b_u\) its rate vector into successful return.
Keep distinct successful destinations separate and add any initial hit mass.
For a time-homogeneous protocol, the return probability from an unresolved state is a
component of \(\int_0^{T_u}e^{Q_ut}b_u\,dt\). A finite piecewise
constant protocol composes such continuous matrix-exponential
kernels with its fixed intervention maps.  This proves rate
continuity.  Equation~\eqref{eq:v10-exposure-bound} follows because
the integral of a measurable function bounded between zero and one
changes by at most the total-variation distance between its laws.
For the competing clocks, revision occurs first at time \(t\) with density
\(r e^{-(r+f)t}\).  Integrating this density through \(T\) gives
\eqref{eq:v10-failure-race}. Multiplying by the conditional
post-revision return probability gives the final formula.
\end{proof}

The proposed test fixes the exposure before the outcome is known. Its predictions for the examples used to test $H_{\rm L}$ depend on the distinction between availability and incidence.  In the rare hostile family,
the hostile protocol has zero paid-return capacity at every entry
rate. Only its natural incidence varies.  In the rare
revision-demanding family, the interventionally available favourable
protocol has the same positive conditional capacity at zero and
positive natural entry rates.  In the blind-switch and
rate-scaled-reviser families, the return kernel approaches zero
continuously as the relevant rate vanishes, even though the structural test's binary
positive-path indicator remains true at each positive rate.  The
sets \(I_j\) retain the disjoint constraint scales.  A dormant
lineage can cross a hostile interval of length \(L\) with shell
failure hazard \(h\) and, on favourable return, germinate at rate
\(g\) before competing fatal rate \(f\). Its paid restart
probability by a subsequent time \(T\) is
\(e^{-hL}g(1-e^{-(g+f)T})/(g+f)\) in that declared clock class.
The hereditary model without revision has a zero kernel for a protocol
whose success mark requires revision, while the paid nonhereditary
reactor can have a positive one.  Thus the two organisations remain
distinguishable without calling either empirically alive.

The hitting probability follows from standard Markov and viability theory \citep{norris1997,citeAubin}. Constraint-specific time scales also occur in organisational closure \citep{orgClosure}. For the test of $H_{\rm L}$, the profile separates conditional capacity, exposure, speed of recovery and protected restart. An unrestricted viability model with the same full state, guarded law and interventions can compute the same profile by Proposition~\ref{prop:v8-conservative-embedding}. The prediction is therefore not unique to SRC.

\begin{prop}[A continuous capability profile does not select a
nonconstant binary life rule]\label{loc:core-physical-3277}
\label{prop:v10-binary-collapse}
In the fixed finite-state setting of Proposition~\ref{prop:v10-capability-continuity}, let a reaction rate
\(r\in[0,r_1]\) vary continuously while every other declared
physical input stays fixed.  If a proposed label
\(L(r)=\Phi(K_B(r))\in\{0,1\}\) is continuous in the finite-horizon
path-law topology, then \(L\) is constant on \([0,r_1]\).
Consequently any label that distinguishes a zero revision rate from
a positive rate must be discontinuous somewhere on that family.
Moreover, if a single square individual-level return kernel has a per-cycle
irreversible-failure probability at least \(\delta>0\) from every
core state, its spectral radius obeys
\(\operatorname{spr}(K_B)\le1-\delta<1\).  A spectral-radius-one
rule would therefore exclude every mortal individual in that class,
regardless of how many repairs it can make before death.
\end{prop}
\begin{proof}\label{loc:core-physical-3295}
For completeness, uniformise the marked jump law at a common positive rate $a$ on the compact parameter interval. Include self jumps, transactions and the null proposal. Conditional on $n$ proposals use the same ordered times and telescope the $n$ transition factors. A path test in $[0,1]$ differs in mean by at most $n\|Q-Q'\|_\infty/a$, where the norm is the maximal absolute row sum on the expanded marked rates including the compensating diagonal. Averaging over the proposal count gives $T\|Q-Q'\|_\infty$. Sum over fixed segments. Pointwise continuity for arbitrary time dependence is insufficient. A triangular hazard of area one supported on $[r,2r]$ tends pointwise to zero as $r\downarrow0$, while the event probability on a fixed positive horizon tends to $1-e^{-1}$.
The continuous image of the connected interval \([0,r_1]\) in the
discrete space \(\{0,1\}\) is a singleton.  For the second claim,
the return kernel is a nonnegative substochastic matrix whose row
sums are at most \(1-\delta\).  Its spectral radius is at most its
maximum row sum.
\end{proof}

Thus a binary rule \(\Phi=\mathbf1\{q_T>0\}\) retains the blind-switch
discontinuity at zero.  Demanding an open neighbourhood of positive
rates does not remove it: every \(r>0\) with positive return has
some such neighbourhood by continuity.  A fixed neighbourhood size or a cut-off for recovery probability introduces a scale that requires independent justification.  In the
failure race \eqref{eq:v10-failure-race}, requiring eventual return probability strictly above one half is equivalent to \(r>f\). Changing the failure hazard can reverse the verdict without changing the reviser.  A branching offspring
operator can cross spectral radius one, but that is a result about
descendant lineages and cannot by itself classify a sterile
individual.  These examples rule out specific ways of identifying living status from the profile. They leave open the possibility of a different physical criterion for life.

Neither \(K_B\) nor the present physical axioms justify a binary rule \(\Phi(K_B)\) identifying all and only biological life. Such a rule would need independent support, for example through comparison with systems already classified as living or nonliving or through a physical transition that singles out the proposed boundary.

\subsection{Testing the pointwise life identity during terminal activity}\label{ext:3627}
\label{sec:hl-terminal-active}

The current structural predicate is a capacity of the \emph{present} state.
It therefore makes a definite prediction about an organism after
irreversible loss of its reviser but before loss of its other vital
organisation.  To test that prediction, state the biological premise
separately: an intact cell that continues endogenous work uptake,
ordinary maintenance, and integrated vital activity is still alive
through a terminal interval, even if a particular future adaptive
capacity can no longer be restored.  For comparison, loss of membrane integrity is one operational criterion for cell death \citep{histNCCD}. The loss of a particular future repair option need not imply this loss of integrity. The life premise is an additional assumption.

\begin{prop}[Terminal-active obstruction to pointwise $H_{\rm L}$]\label{loc:core-physical-3337}
\label{prop:hl-terminal-active}
Under the preceding independent life premise, pointwise identity of
the scoped predicate with living status fails in the finite, fuel-paid
reaction class, even with one boundary and challenge record fixed
before the lesion.  More precisely, for any \(\ell,f>0\) there is a
bounded model with an SRC core \(C\), a terminal-active set \(A\),
and organisational failure \(F\), in which the scoped predicate is false
at every state of \(A\) while the premise classifies \(A\) as alive.
For a lineage initially in \(C\),
\[
 \Pr\{X_t\in A\}
 =\ell\int_0^t e^{-\ell s}e^{-f(t-s)}\,ds>0
 \quad(t>0),
 \tag{\thesection-L4}\label{eq:hl-terminal-occupancy}
\]
and, conditional on entry into \(A\), the active interval exceeds
\(h\) with probability \(e^{-fh}\).
\end{prop}
\begin{proof}\label{loc:core-physical-3356}
Choose a finite structural witness with internal, work-paid uptake, ordinary
repair, revision, and restoration cycles in its registered cores.
Hold the actual environment at its initial regime both before and after the lesion.
The other registered challenge edges remain counterfactual tests of
the scoped capacity.  Choose its ordinary prelesion activity to have no
exit from the initial core until the lesion. For example, take the
charged phases of the compartment in Theorem~\ref{thm:v7-identifiability},
cap its store at two and gate switching on mismatch only. Keep the
four sublethal diagnostics, with positive restoration rate. In either
charged phase, compatible fuel pays directly for maintenance and toggles
the operating bit described below. Keep both phases in the same core.
Add an independent lesion clock of rate \(\ell\) that irreversibly
removes the reviser and every endogenous route to reassemble or
replace a reviser, while
leaving its bounded work-uptake and ordinary-repair cycles active in
the same descendant-supported organisation.  Call these latter
states \(A\).  They retain the measured vital activity required by
the independent premise, but no state in \(A\) can belong to an
eligible region or return to an eligible revision core, because every
outgoing required revision is disabled.  Add an independent rate-\(f\)
organisational-failure clock from \(A\) to \(F\).  The lesion time is
exponential with rate \(\ell\), and the subsequent active residence
time is exponential with rate \(f\), giving
\eqref{eq:hl-terminal-occupancy}.  The process remains finite and
nonexplosive. Its internal maintenance and revision channels obey the
work ledger, while lesion and failure are damage clocks.  The premise assigns living
status to \(A\) until \(F\), while the structural test assigns zero throughout \(A\).
Include all operating phases in the same full core before the lesion and in $A$ afterwards, with no exit from $A$ except failure. The lesion exceeds the reversible diagnostic damage. For any positive hazards choose $0<\tau\le1/[10(1+\ell+f)]$ and tolerance $1/4$. An aligned operating bit flips at rate $4/\tau$ with each event paid from fresh fuel. The mismatched clamp disables it. Neither damage clock rings through $\tau$ with probability at least $.9$, and the joint event of no damage proposal and at least one operation has probability at least $.9(1-e^{-4})>1/4$.
\end{proof}

This counterexample depends on the stated life premise. It does not establish that any particular cell has lost every physical route to revision. One alternative is to classify a lineage as living from its first funded entry into an SRC core until it loses both active and protected dormant organisation. In a finite marked process with a monitor using only the record to date, entry and terminal loss are stopping times. Hold the initial law, target, interventions and monitor fixed. For a finite homogeneous jump process the probability of entry by a fixed time \(t\) then varies continuously with the rates. Indeed, make the entry marks absorbing in the augmented generator \(Q\) and sum the corresponding entries of the initial law times \(e^{tQ}\). The same argument uses a finite product for fixed piecewise-constant protocols. Recomputing a core from positive-rate reachability can change the target discontinuously at zero rate, as in Section~\ref{phys:lesion}.

This history-based rule gives the intended timing in the \(C\to A\to F\) example. Yet the hereditary compartment lineage of Theorem~\ref{thm:v9-hl-heredity-separation} funds its own operation and never enters the SRC core. The same rule admits the theorem's nonhereditary reactor. If the hereditary lineage meets an independent benchmark for minimal life, the rule fails as a necessary condition. Neither the core-entry event nor the choice of boundary and challenges has been justified as the onset of \emph{all} life. A fully matched viability model reproduces the stopping times and their laws by the identity embedding of Proposition~\ref{prop:v8-conservative-embedding}.

We therefore do not adopt this history-based rule as $H_{\rm L}$. To determine whether renewable self-revision is an adaptive transition within life, we need independent evidence for a basal criterion of living status. Identifying birth with entry into the scoped core would prejudge that question.

\subsection{How to distinguish a physical self-model from an external interpretation}\label{ext:3710}
\label{sec:physical-model-criterion}

An observer who knows the full microstate of a Markov system can usually compute conditional probabilities of future events. To attribute that prediction to the system itself, we require evidence of a physical register and of operations performed by the same lineage.

\begin{definition}[Ongoing unified self-model realisation]\label{loc:core-physical-3412}
\label{def:physical-self-model}
Over a nonzero interval, the continuing material lineage contains an
identifiable register \(m_t\), a connection to a sensor of the lineage's own state, an update operation \(\mathcal U\), a counterfactual readout operation \(\mathcal G\), and a coupling to the decision process. The realisation is a funded self-model when:
\begin{enumerate}
\item \(\mathcal U\) rewrites \(m_t\) after relevant actions,
observations, and changes in the lineage's own work, maintenance, and
reviser states or their coarse sufficient proxies.
Its measured work and material costs appear in
\eqref{eq:physical-work-ledger};
\item from the same register, \(\mathcal G\) physically generates a
consistent joint distribution \(\widehat Q_t^a\) over that lineage's
possible material continuations for at least two represented action
paths in its reachable repertoire, including futures of unchosen
actions. The paths need not both be executable at every instant.
At each time, its marginals for different prediction horizons are projections of the same joint law.
Learning may revise that law rather than obey exact Bayesian
conditioning. It can retain joint
dependencies among work, integrity, routing, and environment rather
than only separate marginals;
\item the focal sensor connector is part of the apparatus. It binds
these distributions to the lineage supplying the register's material
support, rather than to an externally supplied name. Selectively
changing the connector while holding other inputs fixed changes the
predicted focal futures when connected systems differ;
\item in at least one reachable matched state, selectively intervening
on the register's predicted continuation relations while holding
plant state and observations fixed changes its revision gate or
preparatory choice. The coupling can remain operative through stable
periods without an actual revision or during a temporary actuator
blockade. Thus the counterfactual representation is causally used,
rather than merely decodable by an outside analyst.
\end{enumerate}
The model may be inaccurate. Accuracy is a separate learning property.
The criteria specify an implemented causal architecture, not merely a
behaviour trace or verbal self-report.
\end{definition}

A policy table mapping current cues to a single action provides no physical readout of the futures associated with unchosen actions and fails condition
2. A static table that an analyst can mathematically decode into a
predictive law also fails unless the system actually updates, reads, and
uses that law as in conditions 1--4. Conversely, a lookup circuit that
physically stores the complete joint counterfactual family, updates it
from its own sensors, and uses it to revise constraints satisfies the
criterion as an implicit model. There is no functional reason to exclude
a genuinely equivalent implementation solely because its gates are
arranged as a table.

\begin{thm}[Canonical own-continuation state]\label{loc:core-physical-3464}
\label{thm:canonical-own-state}
Consider a controlled stochastic process with finite action and observation
alphabets, a physically connected focal lineage and an absorbing lineage-failure event.
Let \(\mathcal H\) be the set of histories through which the focal lineage survives.
Ordinary actions retain the same focal connector until that lineage
fails. Swapping connectors is a separate diagnostic intervention.
Histories include exactly the conditioning observations, including any sensed material variables. Use consistent nonanticipating controlled laws on common action words, padding unavailable choices by failure. Exact prediction here means a statewise readout of the whole conditional law.
For every finite horizon \(n\), action word \(a_{1:n}\), and event \(B\)
in the joint future observation and material history, define
\[
Q_h^{a_{1:n}}(B)
 =\Pr_h\!\left(B,\ \tau_{\rm fail}>n
       \mid\operatorname{do}(a_{1:n})\right).
\tag{\thesection-P3}\label{eq:canonical-own-law}
\]
Define \(h\sim h'\) when all such viable-continuation subprobabilities
agree for all horizons, action words, and events, always using the
lineage physically connected to the controller rather than a
query-supplied index. Then:
\begin{enumerate}
\item \(\sim\) is preserved under extension by the same action and the same next observation of positive probability on which the lineage survives. Thus \(h\sim h'\) implies \(hao\sim h'ao\).
\item The quotient \(\mathcal H/{\sim}\) is a sufficient recursively
updatable predictive state for all viable continuation queries.
\item Every exact physical controller whose complete query-time
decision state, including currently sensed own variables, answers all
these queries with no additional history input must distinguish
distinct quotient classes. If the
quotient has \(N<\infty\) reachable classes, at least \(N\) physical
decision states, or \(\lceil\log_2N\rceil\) binary bits, are required.
\end{enumerate}
The quotient may be infinite. The theorem does not assert affordable
physical construction or spontaneous assembly.
\end{thm}
\begin{proof}\label{loc:core-physical-3499}
Take an alive observation \(o\) after action \(a\), with
\(p=Q_h^a(\{o\})>0\). For any later action word \(b\) and event \(B\),
controlled conditionalisation gives
\[
Q_{hao}^{b}(B)
 =\frac{Q_h^{(a,b)}(\{o\}\times B)}{Q_h^a(\{o\})}.
\]
The restriction to $o$ integrates out any unsensed first-step material coordinates.
If \(h\sim h'\), numerator and denominator agree, so the two posterior
subprobability families agree. This proves right stability and makes
the update \([h]\xrightarrow{a,o}[hao]\) well defined. The output
\([h]\mapsto Q_h^{a_{1:n}}(B)\) is well defined by equivalence,
proving sufficiency. If a physical controller maps two nonequivalent
histories to the same complete query-time state, some query has
different correct answers although the physical readout sees the
same state and query,
a contradiction. State and bit bounds follow.
\end{proof}

\begin{cor}[Identical reflexes with different prospects for survival]\label{loc:core-physical-3519}
\label{cor:reflex-not-model}
There are two physically distinguishable histories of the system's resources for which
the same one-state reflex is optimal, yet an exact self-model requires at
least two decision states. Suppose that holding preserves the lineage with certainty in
both histories, while a paid but unchosen revision preserves it with
probability \(1/4\) in the first and \(3/4\) in the second. Both optimal policies choose to hold, so their action lookup may be identical. Their
action-conditioned viable-continuation laws differ and the canonical
quotient has at least two classes.
\end{cor}
\begin{proof}\label{loc:core-physical-3530}
The two one-step probabilities for the intervention \emph{revise} are unequal,
so the histories are nonequivalent in Theorem~\ref{thm:canonical-own-state}. Its lower bound requires two states for
an exact predictive readout. The action \emph{hold} has survival probability
one in both histories, so the one-state reflex is optimal on the
stated task. The difference is not a relabelling of the reflex's
action output.
\end{proof}

\begin{prop}[Why behaviour alone cannot certify this model]\label{loc:core-physical-3540}
\label{prop:no-behavioral-model-certificate}
For any finite experiment with finite histories and a controller
satisfying Definition~\ref{def:physical-self-model}, suppose a policy table has access to a sufficient history and can sample the joint law of action and all plant-relevant resource transactions given that history. Assume a common conditional plant kernel given those variables. Then a policy lookup reproduces the external action and survival traces. A physical implementation must also fund the lookup. Thus finite behaviour alone cannot
establish conditions 1--4. A bare reflex or policy lookup fails the
physical readout and intervention conditions. A table implementing
those conditions is an implicit model rather than a counterexample.
\end{prop}
\begin{proof}\label{loc:core-physical-3548}
At each reachable history $h$ store the conditional row $k_h(a,d)$ for action $a$ and transaction $d$. Choose arbitrary unused rows. The probability of a trace is the product along its history of $k_h(a,d)p_h(o\mid a,d)$ with the common plant kernel $p_h$ for the next observed outcome $o$. Induction therefore gives the same trace law. Matching the marginals alone is insufficient. For example, an action and a debit, each uniformly distributed over two values, can coincide in one controller and take opposite values in another. If survival requires equality, the survival probabilities differ by one. A table over public histories also cannot recover information in a private sensor without access to it. The table need not physically generate
or use the unchosen-action continuation laws, so external equivalence
does not imply Definition~\ref{def:physical-self-model}. If it is
augmented to execute all of that definition's operations, it no
longer has only a policy lookup.
\end{proof}

The physical self-model in Definition~\ref{def:physical-self-model} requires the lineage to realise, update, fund and causally use a joint counterfactual readout. The predictive-state theorem supplies canonical information
that an exact implementation must carry. The definition
states what it means for that information to be an ongoing model in
the system. Neither statement identifies subjective experience.

\subsection{Endogenous revision with several resources}\label{ext:3878}

Let \(|\C|\geq2\), and let an environmental regime \(z\in\C\) last \(H\geq1\) operations. One routing mode \(c=z\) can transduce that regime's fuel packet. A nonmatching mode receives no compatible packet and can only lose resources. A ligand-sensitive gate, itself included among the material components \(\mathbf q\), enables \(c\to z\) when sufficient active revision components \(\mathbf u\) are present. The gate is a reaction channel inside the system, not an external policy. A change consumes \(\rho>0\) units of stored work and a vector \(\mathbf r\geq0\) of revision-component capacity, with at least one \(r_i>0\). Physical exhaustion makes that reaction impossible.

The work store, maintenance components and revision components have finite capacities \(E\), \(\mathbf Q\) and \(\mathbf U\), respectively. Each compatible operation, while \(\mathbf q>0\), receives an external packet of \(F\geq g+\mathbf1^{\mathsf T}\mathbf a+\mathbf1^{\mathsf T}\mathbf b+1\) work-equivalent units. At each operation, after paying for any required revision, the apparatus spends \(\mu\geq0\) units of stored work maintaining its gate or optional model. The reserve must stay strictly positive after each debit, before any packet gain is credited. Thus a switch from a full store requires \(E-\rho-\mu>0\) to last until the first packet arrives. The packet then delivers simultaneously \(g\) units towards stored work, \(\mathbf a\) towards maintenance and \(\mathbf b\) towards revision capacity. The apparatus accepts each increment up to the corresponding cap. If these supplies are merely upper bounds, the necessary inequalities below still hold for compulsory switching. Sufficiency then requires actual simultaneous delivery or a direct check of each reachable stock trajectory. At least one packet unit is exported as waste. Capped surplus is also exported. At the end of each epoch an external insult disables \(\mathbf d\) maintenance units. Deactivated units remain as material sites available for repair. The combined number of active and inactive sites of each type is fixed. Write \(e\) for the current work reserve, \(f\) for the cumulative number of accepted packets and \(w\) for cumulative waste in work-equivalent units. Take packet yields and insults componentwise nonnegative. Waste includes the dissipation from both work debits, consumed revision capacity and disabled maintenance content, as well as unincorporated packet exergy. The transaction balance is
\begin{equation}
 e+\mathbf1^{\mathsf T}\mathbf q+\mathbf1^{\mathsf T}\mathbf u+w-Ff=\text{constant}.
 \label{eq:general-ledger}
\end{equation}
This balance accounts for the specified transactions. The unassembled states with \(\mathbf q=\mathbf u=0\) have no active maintenance, gate, or model. They may undergo basal assembly reactions driven by the same external gradient. Those reactions can be stochastic. This fact alone does not classify every pre-core state as nonliving.

For this regular class, consider the epoch-boundary resource core
\begin{equation}
 \mathcal B=\{(e,\mathbf q,\mathbf u,c):
 e=E,\ \mathbf q=\mathbf Q-\mathbf d,\ \mathbf u=\mathbf U,\ c\in\C\}.
 \label{eq:birth-core}
\end{equation}
First entry into this endogenously maintained, renewably revisable core is a \emph{revision-capacity transition}. The reaction laws contain no life label, and the target set does not establish a basal-life boundary. A pre-core organisation may already be living under an independently justified basal assay.

\begin{thm}[Renewable revision threshold]\label{loc:core-physical-3580}
\label{thm:renewable}
For the regular class above with simultaneous delivery up to the caps, the endogenous gate that installs \(c=z\) at the beginning of each epoch keeps the lineage viable with the required matching operations and epoch returns from \(\mathcal B\) through \emph{every} infinite sequence of regimes if and only if
\begin{align}
 E&>\rho+\mu, & \mathbf Q&>\mathbf d, & \mathbf U&\geq\mathbf r,\label{eq:startup-condition}\\
 H(g-\mu)&\geq\rho, & H\mathbf a&\geq\mathbf d,
 & H\mathbf b&\geq\mathbf r.\label{eq:renewal-condition}
\end{align}
Vector inequalities are componentwise. The first line specifies the conditions for immediate physical feasibility. The second specifies those for replenishing work, maintenance components, and the \emph{capacity to revise again}. If any inequality fails, an infinite alternation of two regimes makes this core strategy fail after finitely many epochs. If nonmatching operations have no positive resource yield, delaying a required revision while still making every prescribed change cannot repair the failed inequality.
\end{thm}
\begin{proof}\label{loc:core-physical-3590}
Assume \eqref{eq:startup-condition}--\eqref{eq:renewal-condition}. At an epoch boundary, the least resource state in \(\mathcal B\) has positive maintenance stocks, a full work reserve and enough revision components. A required revision leaves work \(E-\rho>\mu\) before the first model or gate debit and leaves \(\mathbf U-\mathbf r\geq0\). Each of the \(H\) matching operations changes the reserve by \(g-\mu\) up to its cap, restores up to \(\mathbf a\) maintenance units and regenerates up to \(\mathbf b\) revision units. The second line of conditions restores work to \(E\), maintenance components to \(\mathbf Q\), and revision components to \(\mathbf U\) before the insult. The insult returns maintenance components to \(\mathbf Q-\mathbf d>0\). Hence \(\mathcal B\) is controlled invariant, proving persistence by induction for arbitrary regime sequences.

For necessity, start with a demand different from the installed mode and alternate the two regimes, so every epoch requires revision. Failure of any startup condition prevents a viable first epoch. If \(H(g-\mu)<\rho\), the reserve falls by at least the positive difference on each alternation after it drops below its cap, and a finite store eventually cannot pay the next revision. If \(H\mathbf a<\mathbf d\) in any coordinate, that essential maintenance coordinate loses a positive amount per epoch and eventually reaches zero. If \(H\mathbf b<\mathbf r\) in any coordinate, that revision component loses a positive amount per switch and eventually cannot enable another revision. Caps cannot reverse a negative net balance. Even if a switch is made early, take one matching operation in every demanded epoch, starting the count at the initially installed mode. Each interval from one such match to the next on the alternating sequence requires a paid change. Thus the first \(n\) epochs incur at least \(n\) switch debits. A delay brings no positive increment before the first compatible gain. With at most \(H\) matching operations, total gains net of operating costs are at most \(H\max\{g-\mu,0\}\) for work and at most \(H\mathbf a,H\mathbf b\) for the other stocks. If \(g<\mu\), even the upper bound zero leaves the compulsory switch debit \(\rho>0\) unpaid by the epoch's gains. Thus delay cannot remove any obstruction.
\end{proof}

\begin{cor}[Finite stocks and regeneration of switching capacity]\label{loc:core-physical-3596}
\label{cor:reviser}
If \(\mathbf b=0\) and some required revision consumes \(r_i>0\), a finite initial stock \(U_i\) supports at most \(\lfloor U_i/r_i\rfloor\) such switches, regardless of how well energy and ordinary maintenance components are replenished. If \eqref{eq:startup-condition}--\eqref{eq:renewal-condition} hold with \(\mathbf b>0\) on the consumed coordinates, the same finite material system can support arbitrarily many switches.
\end{cor}
\begin{proof}\label{loc:core-physical-3600}
Without regeneration, \(u_i\) decreases by \(r_i\) on every required switch and never increases. The next switch is disabled once fewer than \(r_i\) units remain. With regeneration, Theorem~\ref{thm:renewable} returns every revision coordinate to its cap after each epoch, so induction allows arbitrarily many switches.
\end{proof}

If the harvest and repair rates \(g(J),\mathbf a(J),\mathbf b(J)\) are nondecreasing functions of external fuel flux \(J\), the fluxes satisfying \eqref{eq:renewal-condition} form an upper set. The lower endpoint need not be attained. Within this set, persistence through every regime sequence is equivalent to the startup conditions \eqref{eq:startup-condition}. Outside it, alternating two regimes defeats the gate. When startup is feasible throughout, a boundary between passing and failing fluxes is a \emph{persistence transition}. Basal assembly can produce the same structure on either side. The threshold depends on the system and its environment and need not be a universal biochemical constant.

\subsection{Entry into a renewable core from precursor states}\label{ext:3923}

Let \(P\) be any finite set of pre-core reaction states, including states with no active maintenance or revision components. Suppose the basal reaction process on \(P\) has substochastic transition matrix \(Q_0\), a one-step vector \(\mathbf r_0\) of transition probabilities into \(\mathcal B\), and remaining probability of irreversible dispersal. When the spectral radius \(\varrho(Q_0)<1\), the entry probability is determined by the chemistry's transition probabilities rather than by a declared living initial state.

\begin{thm}[Entry into a renewable revision core]\label{loc:core-physical-3610}
\label{thm:birth}
Under the conditions just stated, the vector of probabilities of ever reaching \(\mathcal B\) from the pre-core states is
\begin{equation}
 \mathbf h=(I-Q_0)^{-1}\mathbf r_0.
 \label{eq:birth-probability}
\end{equation}
If a state has a positive-probability reaction path into \(\mathcal B\), its corresponding entry probability is positive. If Theorem~\ref{thm:renewable}'s conditions then hold, every trajectory that enters \(\mathcal B\) and follows the endogenous gate persists through every subsequent regime sequence allowed by the class.
\end{thm}
\begin{proof}\label{loc:core-physical-3619}
First-step conditioning gives \(\mathbf h=\mathbf r_0+Q_0\mathbf h\). Since \(\varrho(Q_0)<1\), the Neumann series \((I-Q_0)^{-1}=\sum_{k\geq0}Q_0^k\) converges and has nonnegative entries, yielding \eqref{eq:birth-probability}. A positive-probability path contributes a positive term in this series. The persistence statement follows from the invariant core in Theorem~\ref{thm:renewable}, without assuming that any pre-core state was already living.
\end{proof}

For illustration, a passive state may assemble a scaffold with probability \(1/5\), dissolve with probability \(1/10\), and otherwise remain passive. The scaffold may complete the closed machinery with probability \(1/4\), reset with probability \(1/5\), dissolve with probability \(1/20\), or remain. Every positive assembly transition is assumed to be a physically admissible, fuel-paid reaction. Assigning a transition probability cannot substitute for such a channel. Equation~\eqref{eq:birth-probability} gives an exact entry probability \(5/11\) from the passive state. These probabilities illustrate one hypothetical chemistry and imply nothing about the earliest life on Earth. The general result is the division between \emph{formation probability} and \emph{persistence threshold}: the first can be nonzero while the second fails, and vice versa.

\subsection{Deriving assembly from fuel-driven reaction dynamics}\label{ext:3951}
\label{sec:derived-birth}

A positive fuel gradient cannot by itself create a missing reaction channel.
The following results therefore take elementary stoichiometries and positive
propensities as the physical input, calculate whether they can build the
maintenance and revision machinery, and identify a broad class for which
assembly follows with positive probability. No active module, route, or model
is placed in the initial state.

For a finite, nonexplosive, bounded-volume reaction network with states
\(\mathcal X\), initial state \(x_0\), stoichiometric increments \(\nu_j\),
and propensities \(\alpha_j(x)\), define the \emph{reaction closure}
\begin{equation}
R_0=\{x_0\},\qquad
R_{k+1}=R_k\cup\{x+\nu_j:x\in R_k,\ \alpha_j(x)>0\}.
\label{eq:reaction-closure}
\end{equation}
Only physically allowed channels enter this construction. The assembly
channels below accept fuel packets. Decay and dispersal are dissipative.
The closure is computed from elementary reaction laws and initially present
precursors. A path to the completed organisation is not an input.
Use a finite sufficient state for all rates, permissions and targets. Cumulative transaction records can be projected out only while they do not influence these quantities. An effective decision procedure requires decidable positivity and target membership.

\begin{prop}[Deciding whether the reaction laws allow target formation]\label{loc:core-physical-3649}
\label{prop:reaction-birth-decision}
For any target set \(B\subseteq\mathcal X\), the finite continuous-time
Markov reaction system started at \(x_0\) reaches \(B\) with positive
probability if and only if \(R_\infty\cap B\ne\varnothing\), where
\(R_\infty\) is the stabilised closure in \eqref{eq:reaction-closure}.
Stabilisation takes at most \(|\mathcal X|\) iterations. The statement
remains true when an irreversible dispersal reaction competes at every
pre-core state.
\end{prop}
\begin{proof}\label{loc:core-physical-3659}
An event can occur only where its propensity is positive, so induction on
jump count confines every trajectory to \(R_\infty\). Conversely, a state
in \(R_k\) has an explicit finite chain of enabled jumps from \(x_0\).
At each state, the desired jump has positive rate and the total outgoing
rate is finite, hence it has positive probability of occurring before any
competing jump, including dispersal. The product of finitely many positive
conditional probabilities is positive. Since each strict closure iteration
adds at least one of the finite states, the iteration stabilises within
\(|\mathcal X|\) steps.
\end{proof}

\begin{prop}[Absorbing-face obstruction]\label{loc:core-physical-3671}
\label{prop:birth-no-go}
In any mass-action reaction network where every channel that increases an
active maintenance, revision, or model component requires at least one
such active component as a reactant, the face of states with every active component
zero is forward invariant. Arbitrarily favourable external fuel chemical
potential does not change this conclusion unless it enables a genuinely
basal or externally seeded reaction.
\end{prop}
\begin{proof}\label{loc:core-physical-3680}
On the all-inactive face, every propensity for a reaction with positive
active-module stoichiometry is zero because one of its reactant counts is
zero. Reactions that remain enabled cannot increase any active coordinate,
so the all-inactive face is closed under every jump of the Markov process.
Changing only the fuel chemical potential can change rates of enabled
reactions but cannot make a channel with a missing reactant fire.
\end{proof}

The decision procedure above is general but does not yet explain why the
closure should contain a renewable organisation. The following construction shows how such an organisation can arise. Let \(n\ge2\) potential material modules have
inactive and active forms \(I_i,A_i\), one site of either form for each
\(i\). At \(t=0\), every module is inactive, the work store is empty,
and no routing coupler is installed. A designated module \(s\) has a basal
fuel-driven activation \(I_s+\mathsf F_a\to A_s+W\) at rate \(\epsilon>0\).
For each directed edge \(i\to j\) of a catalytic graph \(G\), the reaction
\(A_i+I_j+\mathsf F_a\to A_i+A_j+W\) has rate \(\lambda>0\) whenever its
reactants are present and either no routing coupler is yet installed or
the installed route matches the environmental regime \(z\). The assembly
experiment holds \(z=0\) until completion or dispersal. After installation
of \(c_0\) all assembly reactions thus
remain compatible. Active modules decay to inactive forms at rate
\(\delta\ge0\). A distinguished active reviser \(A_r\), with \(r\ne s\), installs a
physical routing coupler \(c_0\) from \(c=\bot\) at rate \(\sigma>0\)
using a packet \(\mathsf F_c\). Take the basal seed \(A_s\) also to be
the active harvester \(A_h\), so \(h=s\ne r\). It charges one unit
of stored work, up to \(E\ge1\), at rate \(\kappa>0\) per charge and
accepted packet \(\mathsf F_h\), but only when \(c=z\). These
compatibility factors make the routing coupler a physical constraint on
continued work and repair, rather than a label. Before completion, an independent washout or
dispersal event occurs at rate \(\omega>0\). All fuel packets contain at
least one work-equivalent unit beyond what is stored in active modules,
coupler, or reserve, and the surplus is exported as waste. Let
\(F_a,F_c,F_h\ge2\) be the respective packet exergies in work-equivalent
units and \(N_a,N_c,N_h\) their accepted-packet counters. If \(w\)
counts exported work equivalents, then
\begin{equation}
e+\sum_i\mathbf1_{A_i}+\mathbf1_{c\ne\bot}+w
 -F_a N_a-F_c N_c-F_h N_h=\mathrm{constant}.
\label{eq:assembly-ledger}
\end{equation}
At dispersal the remaining stored content is exported. The \(I_i/A_i\) site totals stay fixed. A later routing change consumes
stored work and an active \(A_r\), while catalytic reactions from other
active modules may regenerate \(A_r\). Thus the reviser is a physical,
consumable part of the same reaction network. If at least two physical
routing configurations exist and \(E>\rho\), each paid transition
\(c_0\leftrightarrow c_1\) requires the full active module complex and
the charged reserve \(e=E\) as reactants, and has positive intrinsic
gate rate when a changed environmental regime makes \(c\ne z\). Its propensity is therefore
zero before the completed apparatus first assembles. Its state update is
\((e,A_r,c,w)\mapsto(e-\rho,I_r,c',w+\rho+1)\). It preserves
\eqref{eq:assembly-ledger}. The \(r\)-coordinate can subsequently be
restored only by an enabled catalytic reaction and another accepted fuel
packet. This ties revisability to the same material ledger as assembly.
An active module's decay \(A_i\to I_i\) likewise increases \(w\) by
one work-equivalent unit. The pre-core reaction process has no enabled
\(c_0\leftrightarrow c_1\) channel. Each internally enabled revision
begins when the completed physical machinery and work reserve are
available. To check the route intervention when both routes exist and \(E>\rho\), hold \(z=0\), start with all
modules active and \(0<e=E-1\), and compare the two installed
routes. Only \(c_0\) permits charging. Neither untriggered route
changes in this assay. The matched route stays aligned even when the
store fills, and the mismatched route can never charge enough to
switch. Choose the tolerance below both one half and the positive
probability of a charge before decay in a fixed positive window. After reviser restoration and reserve recharge, the reverse
switch is rearmed and becomes enabled on a mismatch. The route
can then be changed in response to a later environmental shift
\(z=0\to1\), which turns off harvesting and catalytic repair under
\(c_0\) but restores them under \(c_1\).
After \(B_{\rm full}\) first forms, an environmental \(z=0\to1\)
challenge channel has a positive rate \(\gamma>0\). It is disabled
during the assembly experiment, so it does not change the assembly
probability bound.
A self-loop cannot fire because it would require its site to be both active and inactive. We can therefore ignore self-loops. Count work in whole units, with $E,\rho$ positive integers in the unit-payment formulas. Fuel exergies can be real. With fractional capacity and deposits clipped at the cap, the number of charges from empty is $\lceil E\rceil$ and every unretained fraction must be exported. The probability bound below then uses that count in both exponents. If partial deposits are forbidden, a nonintegral cap cannot be reached from empty by unit charges. For fractional revision debits with unit operations, survival through the first operation also requires enough stock after the allowed clipped precharge. All such tests concern actual stocks.

Let \(B_{\rm full}\) mean \(A_i=1\) for all \(i\), \(c=c_0\), and
\(e=E\), before dispersal. Select maintenance and reviser components
among the \(A_i\), and regard every module in this construction as
indispensable for the complete apparatus. This target is an assembled
physical organisation, not literally the one-site representation of the
earlier vector-stock core \(\mathcal B\). Endogenous closure requires
an internal catalytic route to restore \emph{each} indispensable
component after damage. The graph condition for this is derived below.
During a temporary component loss the same lineage remains viable as
long as \(e>0\), the route remains installed, and at least one of its
material catalysts remains active. A single inactive site is therefore not an absorbing failure by definition. Its catalytic repairability depends on the graph. A module is indispensable to
\emph{complete operation}, not required to be active at every instant
for the lineage to continue.
Whether that closed organisation persists under repeated random insults
is a separate stochastic-renewal question.

\begin{thm}[Target formation from catalytic connectivity]\label{loc:core-physical-3767}
\label{thm:catalytic-birth}
For the reaction class just defined, with the displayed positive rates and
fuel channels, \(\Pr_{0}(T_{B_{\rm full}}<T_{\rm disp})>0\) if and only if
the seed vertex \(s\) reaches every module in \(G\). Because \(r\ne s\),
that same reachability condition supplies an incoming catalytic edge to
the reviser. Hence, if both routing modes exist and \(E>\rho\), every assembled \(B_{\rm full}\)
can, on the indicated regime shift, pay for at least one \(c_0\to c_1\) revision and then regenerate
the consumed reviser from another active module and an accepted fuel
packet. This is an \emph{endogenous} single-hit renewable revision
capacity, not a preloaded switch stock. In an otherwise complete apparatus with a matching route, full endogenous single-hit repair closure
of all indispensable modules holds if and only if every vertex has an
incoming edge from another vertex. Strong connectivity is sufficient
for this closure. For a reachable
graph, choose a directed spanning out-tree rooted at \(s\) and put
\begin{equation}
\Lambda=\epsilon+n(n-1)\lambda+n\delta+\sigma+\kappa+\omega.
\end{equation}
Then the quantitative lower bound
\begin{equation}
\Pr_{0}(T_{B_{\rm full}}<T_{\rm disp})
\ \ge\ \frac{\epsilon\lambda^{n-1}\sigma\kappa^E}
                 {\Lambda^{n+E+1}}>0
\label{eq:assembly-lower-bound}
\end{equation}
holds. If \(G\) is strongly connected and the route matches, every single disabled module,
including the reviser, has a fuel-paid catalytic restoration reaction
enabled by another active module in the otherwise complete apparatus.
More generally, if \(G\) is strongly connected and the route matches,
every nonempty proper active subset can restore all other modules by
a finite sequence of fuel-paid catalytic reactions, although random
decay can interrupt that sequence.
If the basal seed rate is zero, assembly cannot begin from the all-inactive state, even when fuel is unlimited and \(G\) is complete.
\end{thm}
\begin{proof}\label{loc:core-physical-3801}
Starting with no active modules, only the basal reaction can first
activate \(A_s\). By induction, all subsequently active modules belong
to the forward-reachable set of \(s\) in \(G\). Decay cannot enlarge
that set. If one vertex lies outside it, \(B_{\rm full}\) is impossible.
If every vertex is reachable, activate \(s\), then follow the edges of
any out-tree in parent-before-child order. This takes \(n\) activation
events and makes all modules active. Schedule the route-installation
event and then \(E\) charging events. Each chosen event is enabled,
requires an accepted fuel packet, and has the stated positive rate.
The total exit rate at each intermediate state is at
most \(\Lambda\): there are at most \(n(n-1)\) catalytic edges,
\(n\) decay events, and one each of basal, route, charging, and
dispersal events. The probability that these \(n+E+1\) designated
events occur consecutively before decay or dispersal is at least the
product in \eqref{eq:assembly-lower-bound}. Since \(r\ne s\) and is
reachable from \(s\), the final edge of a path to \(r\) has an active
source other than \(r\). After the reviser is consumed, that source
remains active and its catalytic reaction restores \(A_r\) with fuel.
If the seed itself were chosen as reviser, one would instead need an
additional incoming edge to it. Basal activation alone would not count
as endogenous restoration. For any indispensable vertex \(j\), after
its single loss all other modules remain active. A catalytic repair
reaction is enabled exactly when some edge \(i\to j\) with \(i\ne j\)
exists. Requiring this for all vertices gives the stated necessary and
sufficient single-hit closure condition.
This tests repair from full occupancy. On two disjoint directed cycles of length at least two, any single loss can be repaired, yet one seed cannot activate both cycles. Under strong connectivity,
every nonempty proper active set has an outgoing edge to an inactive
vertex. Otherwise it would be a closed cut. Under a matching route,
that edge enables one fuel-paid restoration. Repeating gives a finite
path to all active modules without the basal seed reaction. With
\(\epsilon=0\),
the initial all-inactive state
has no enabled activation reaction, proving the last assertion.
\end{proof}

\begin{prop}[Revision changes which continuations are possible]\label{loc:core-physical-3837}
\label{prop:birth-route-causal}
Suppose \(G\) is strongly connected, \(E>\rho\), and the completed
apparatus at \(B_{\rm full}\) faces a shift \(z=0\to1\), with \(z=1\) maintained for the operating test. An operating
event spends one stored work unit and exports one unit to waste. This
challenge channel has zero propensity in the assembly regime \(z=0\)
and positive rate \(\chi\) in the new regime whenever the reserve is positive. Depletion of the reserve constitutes failure. If the route is held at \(c_0\), no
trajectory remains viable through \(E\) operating events, because
neither work charging nor catalytic repair is compatible with \(z=1\).
If the apparatus performs its paid internal \(c_0\to c_1\) revision,
then for every finite \(N\) there is a positive-probability reaction
trajectory that remains viable through \(N\) operating events and
regenerates the consumed reviser. Thus the assembled route is a
constraint on the material process's own possible continuations.
\end{prop}
\begin{proof}\label{loc:core-physical-3853}
With \(c=c_0\ne z\), each operating event reduces the reserve by one and
no charging reaction is enabled. The \(E\)th event exhausts the reserve.
For the internal revision, pay \(\rho\), leaving a reserve of \(E-\rho\ge1\).
Because \(h=s\ne r\), the harvester remains active. Strong
connectivity supplies an active incoming catalyst to the consumed
reviser. Schedule that repair first. Now \(c=c_1=z\), so before each
of \(N\) requested operating events schedule one compatible charging
reaction. The store is below its cap after revision or after the
previous operating event, so each charge is enabled. Each charge is
followed by an operation that leaves at least one unit in reserve. All chosen
events have positive rates and their finite prescribed ordering has
positive probability despite competing decay and dispersal events.
The update \((e,w)\mapsto(e-1,w+1)\) and all scheduled repairs preserve
the ledger \eqref{eq:assembly-ledger}.
\end{proof}

For this reaction class use the transient viable region
\(\mathcal V_{\rm cat}=\{e>0,\ c\in\{c_0,c_1\},\
\sum_i\mathbf1_{A_i}>0\}\). A temporarily inactive module can remain
in the lineage. Under a matching route, strong connectivity lets
the surviving catalysts restore it.

\begin{cor}[Entry into a locally revisable organisation]\label{loc:core-physical-3875}
\label{cor:birth-local-life}
Under strong connectivity, \(E>\rho\), \(\delta>0\), and the displayed
route-dependent work and repair reactions, every assembled
\(B_{\rm full}\) state in its matching initial regime passes the rearmed version of the local self-revising support test of Definition~\ref{def:local-stochastic-life}. 
Here, rearming the switch at a matched endpoint means that the next stipulated mismatch would enable the change. For the literal test of a positive instantaneous switching rate, inspect the state after that next mismatch, while the restored stock is still present. Write $R_{\rm arm}$ for the rearmed target. From the all-inactive state,
\begin{equation}
\Pr_0(T_{R_{\rm arm}}<T_{\rm disp})
\ge \frac{\epsilon\lambda^{n-1}\sigma\kappa^E}
          {\Lambda^{n+E+1}}>0.
\label{eq:local-life-birth-bound}
\end{equation}
In the random-graph ensemble of Corollary~\ref{cor:random-assembly},
the unconditional lower bound is this expression multiplied by
\(1-2/(n-1)\) for \(n\ge9\) and \(p\ge4\log n/n\).
\end{cor}
\begin{proof}\label{loc:core-physical-3893}
From \(B_{\rm full}\) in \(z=0\), damage to a single active module can be repaired by another active catalyst via a fuel-paid reaction because
strong connectivity supplies an incoming edge. This repairs an
indispensable component while preserving \(e=E>0\). After a shift
\(z=0\to1\), the paid \(c_0\to c_1\) reaction is enabled and leaves a reserve of \(E-\rho\ge1\) and at least \(n-1\ge1\) active catalysts.
Under \(c_0\ne z\), charging and catalytic repair were disabled.
Under \(c_1=z\), both are enabled. A remaining catalyst restores
the consumed reviser with fuel, and \(A_s\), distinct from the
reviser, charges the reserve back to \(E\) by \(\rho\) further fuel
packets. This finite, safe, same-lineage event sequence transduces
fuel, repairs a component, changes a material constraint at work cost,
and regenerates the reviser, all inside \(\mathcal V_{\rm cat}\).
Each environmental flip is a marked change of regime in the joint process. Transduction, repair and revision are internal reactions. The sequence gives a rearmed endpoint. The instantaneous conversion propensity there is zero while the match persists. An allowed further flip enables conversion and leaves the funded witness available. Here the intrinsic channels for each operation may respond to a marked environmental change. No external operation repairs or revises the apparatus. If a positive-rate return challenge is allowed, appending it to the witness gives the literal $R_{\rm loc}$ test at the assembled start. The same lower bound applies to reaching such a start. To observe the final enabling event itself, include the probabilities of the intervening operations and the race for the return flip. If the regime stays fixed after its first change, the instantaneous test at the end of the witness fails.
Theorem~\ref{thm:catalytic-birth}'s path-probability bound gives
\eqref{eq:local-life-birth-bound}. The random-ensemble statement follows
from Corollary~\ref{cor:random-assembly}.
\end{proof}

This criterion can be derived from a random catalytic chemistry without
choosing a successful assembly route. Let every ordered edge between
distinct modules occur independently with probability \(p\), while the
same basal seed and fuel transactions remain available.

\begin{cor}[A random-network assembly regime]\label{loc:core-physical-3918}
\label{cor:random-assembly}
At every \(n\ge2\) and \(0\le p\le1\), the probability of sampling a graph that permits target formation with positive probability satisfies the upper bound
\begin{equation}
\Pr_G\{\Pr_0(T_{B_{\rm full}}<T_{\rm disp})>0\}
\le \bigl[1-(1-p)^{n-1}\bigr]^{n-1}.
\label{eq:random-birth-obstruction}
\end{equation}
In particular, if \(p\le(\log n-a_n)/n\) for a sequence
\(a_n\to\infty\), the probability of sampling a graph that permits target formation tends to zero.
For \(n\ge9\) and \(p\ge4\log n/n\), the probability over reaction
networks that the initially inactive system has a positive target-formation
probability \emph{and} single-module reviser restoration is at least
\(1-2/(n-1)\). Unconditionally over the random network and its
reaction trajectories, the target-formation probability is at least
\begin{equation}
\left(1-\frac{2}{n-1}\right)
\frac{\epsilon\lambda^{n-1}\sigma\kappa^E}
     {\Lambda^{n+E+1}}.
\label{eq:ensemble-birth-bound}
\end{equation}
For each fixed graph in which \(s\) reaches every vertex, if there is
no other irreversible sink, the probability of reaching \(B_{\rm full}\)
before dispersal tends to one as \(\omega\downarrow0\).
\end{cor}
\begin{proof}\label{loc:core-physical-3944}
For every nonseed vertex \(j\), at least one incoming edge is necessary
for it to be activated from the seed. The events that distinct target
vertices have no incoming edge use disjoint ordered-edge sets, so they
are independent and each has probability \((1-p)^{n-1}\). The probability
that every nonseed vertex passes this necessary condition is exactly
the right side of \eqref{eq:random-birth-obstruction}. If
\(p\le(\log n-a_n)/n\), then \(p=O(\log n/n)\), and
\((n-1)(1-p)^{n-1}\ge\exp(a_n-o(1))\to\infty\). Therefore the right
side is at most \(\exp[-(n-1)(1-p)^{n-1}]\to0\).

A directed graph that is not strongly connected has a nonempty proper
vertex set with no outgoing edge. For a set of size \(k\), that event
has probability \((1-p)^{k(n-k)}\). A union bound and symmetry of
\(k\) and \(n-k\) give
\begin{align*}
\Pr(G\text{ not strongly connected})
&\le\sum_{k=1}^{n-1}\binom{n}{k}(1-p)^{k(n-k)}\\
&\le2\sum_{k=1}^{\lfloor n/2\rfloor}
       \left(ne^{-pn/2}\right)^k
 \le\frac{2}{n-1},
\end{align*}
because \(p\ge4\log n/n\) makes the parenthesised term at most
\(1/n\). Strong connectivity implies seed reachability and
single-module repair, so Theorem~\ref{thm:catalytic-birth} yields
\eqref{eq:ensemble-birth-bound}.
For the final statement, set \(\omega=0\). From every pre-target
reaction state reachable from the stipulated all-inactive initial state,
the same seed-and-out-tree construction, omitting
already completed activations, has a positive-probability path into
\(B_{\rm full}\). There are finitely many distinct states of the active sites, installed route and reserve, which determine every future propensity. Hence a
uniform positive probability of hitting the target within a bounded
number of jumps exists, and repeated trials hit it almost surely.
An independent exponential dispersal clock of rate \(\omega\) gives
\(\Pr(T_{B_{\rm full}}<T_{\rm disp})=\mathbb E[e^{-\omega T_{B_{\rm full}}}]\to1\)
by bounded convergence.
\end{proof}

The reaction-closure test, catalytic connectivity criterion and random-network bound determine access to a revisable organisation from the stated reaction rules. They require no separately supplied assembly path. A missing basal reaction or an inaccessible indispensable module can still make formation impossible. An energy gradient alone determines neither the reaction graph nor survival under unbounded stochastic damage.

\subsection{An untargeted catalytic switching ensemble and its growth boundary}\label{ext:4322}
\label{sec:v6-untargeted-emergence}

The preceding finite assembly model samples or specifies reactions that can assemble the apparatus.  The following simpler chemistry asks a
different question: when do ordinary fuel-paid replication, degradation,
and reversible molecular conversion themselves generate a renewable
change of the fuel-using constraint?  It has no controller, gate that selects the correct route, reset mechanism informed by the target, or protected update.  The test concerns the emergence of one aspect of chemical organisation. It does not derive the full SRC criteria for life or consciousness.

Consider a bounded compartment with a finite, one-use precursor \(P\)
and two catalytic conformers \(C_0,C_1\).  In regime \(z\in\{0,1\}\),
the fuel-paid reactions are
\[
 P+F_n\xrightarrow{\varepsilon/2}C_i+W,\quad
 C_i+F_z\xrightarrow{b_{iz}}2C_i+W,\quad
 C_i+F_s\xrightarrow{q}C_{1-i}+W,\quad
 C_i\xrightarrow{d}\varnothing+W,
 \qquad i=0,1. \tag{\thesection-E1}\label{eq:v6-reactions}
\]
The first reaction consumes the only precursor. Competing precursor
washout occurs at rate \(\omega\).  After that one nucleation attempt,
every conformer descends by replication or conversion from the first
one.  Each replication and conversion accepts a measured fuel packet.
Its free-energy input and dissipated output are included in the work
ledger of Definition~\ref{def:physical-work}.  Chemostatted packet
concentrations define the rates \(b_{iz},q\).  If those fluxes cannot be
supplied, this rate model is inapplicable.  Density-dependent loss at
rate \(\beta N\) per conformer, where \(N=C_0+C_1\), represents finite
compartment space and exports the removed material.  No reaction rate
tests whether the organisation is living or whether a conversion is
beneficial.  In particular, \(q\) is the same in both environmental
regimes.  Differential fuel use, followed by selection among the
conformers, determines the direction of compositional change.

To generate a candidate chemistry, draw the four \(b_{iz}\)
and \(q\) from a continuous joint law with positive density on a
specified nonnegative range.  The symmetric slice
\[
 b_{00}=b_{11}=a,\qquad b_{01}=b_{10}=b,
 \qquad a>b\ge0,\quad d>0 \tag{\thesection-E2}\label{eq:v6-symmetry}
\]
is analytically soluble. It is not the rule used to select successful
draws.  A region around this slice in which the system persists has positive probability under any such prior with positive density there.

After a nonzero inoculum, the density-dependent mass-action limit is
\[
 \dot x=A_{z(t)}x-\beta(\mathbf1^{\mathsf T}x)x,
 \qquad x=(x_0,x_1)^{\mathsf T},\quad \beta>0, \tag{\thesection-E3}\label{eq:v6-ode}
\]
where, putting \(u=a-d\), \(v=b-d\),
\[
 A_0=\begin{pmatrix}u-q&q\\q&v-q\end{pmatrix},\qquad
 A_1=\begin{pmatrix}v-q&q\\q&u-q\end{pmatrix}.
 \tag{\thesection-E4}\label{eq:v6-matrices}
\]
Thus \(C_i\) is both a fuel-uptake catalyst and the material that can
be converted into a different uptake catalyst.  The conversion channel
is retained and replenished in the positive population. No separately
preloaded one-use switch is assumed.  For constant \(z=0\) and \(q=0\),
the \(C_0\) lineage self-maintains when \(u>0\).  We now ask whether
the same chemistry survives a prescribed environmental transition
schedule that defeats both fixed conformers.

\begin{thm}[Exact catalytic-mode transition diagram]\label{loc:core-physical-4059}
\label{thm:v6-emergence-diagram}
In each period, let \(z(t)=0\) for the first interval of length \(H\) and \(z(t)=1\) for the next interval of length \(H\).  Put
\(m=(u+v)/2\), \(h=(u-v)/2>0\), and \(r=\sqrt{h^2+q^2}\).
For \(q>0\), the principal linear Floquet exponent per unit time is
\[
 \Lambda(q,H)=m-q+\frac1H\operatorname{arsinh}
       \left(\frac q r\sinh(rH)\right).
 \tag{\thesection-E5}\label{eq:v6-floquet}
\]
For every nonzero nonnegative initial \(x\), the nonlinear system
\eqref{eq:v6-ode} converges to zero if \(\Lambda\le0\), and to a
strictly positive \(2H\)-periodic orbit if \(\Lambda>0\).
For \(q=0\), both fixed conformers have exponent \(m\) under this
alternation.

Suppose \(u>0\) and \(m<0\).  Then a fixed conformer persists in its
matching constant regime but neither fixed conformer persists under
alternation.  For each \(q>0\), \(\Lambda(q,H)\) increases strictly
with \(H\) from \(m\) to \(m-q+r\).  Hence, when \(m-q+r>0\), a unique
critical epoch length \(H_c(q)\) satisfies
\(\Lambda(q,H_c)=0\).  Longer epochs support a positive, periodically
changing catalytic organisation. The organisation collapses under shorter epochs in this deterministic class.  For every fixed finite \(H\),
\[
 \lim_{q\downarrow0}\Lambda(q,H)
 =\lim_{q\to\infty}\Lambda(q,H)=m<0. \tag{\thesection-E6}\label{eq:convextreme}
\]
Consequently, if \(\Lambda(q_*,H)>0\) for some intermediate \(q_*\),
the successful conversion rates form a bounded nonempty open set:
too little conversion and too much conversion both fail.  In long
epochs the composition approaches the leading eigenvector of each
\(A_z\), so the majority conformer changes with the environment
without a gate that senses the environment.
If \(u\le0\), conversion cannot rescue the system: the total
abundance satisfies \(\dot N\le uN-\beta N^2\) and tends to zero.
If \(m>0\), even a fixed conformer has a positive alternating
growth exponent, so renewable mode change is unnecessary for
persistence in this environment family.
\end{thm}
\begin{proof}\label{loc:core-physical-4100}
Let \(J=\operatorname{diag}(1,-1)\) and
\(K=\left(\begin{smallmatrix}0&1\\1&0\end{smallmatrix}\right)\).
Then \(J^2=K^2=I\), \(JK=-KJ\), and
\(A_0=(m-q)I+hJ+qK\), \(A_1=(m-q)I-hJ+qK\).
The trace-zero parts square to \(r^2I\).  Writing
\(B_\pm=\cosh(rH)I+\sinh(rH)(\pm hJ+qK)/r\), the period
matrix is \(M=e^{2(m-q)H}B_-B_+\), with
\[
 \det(B_-B_+)=1,\qquad
 \tfrac12\operatorname{tr}(B_-B_+)
 =1+2(q^2/r^2)\sinh^2(rH).
\]
The two eigenvalues of \(B_-B_+\) are reciprocal. By the
double-angle identity for \(\cosh\), the larger is
\(\exp\{2\operatorname{arsinh}[(q/r)\sinh(rH)]\}\).
Multiplying by \(e^{2(m-q)H}\) and dividing the logarithm by
\(2H\) gives \eqref{eq:v6-floquet}. With \(q=0\), \(M=e^{2mH}I\).

For the nonlinear assertion, let \(y\) solve \(\dot y=A_{z(t)}y\)
from the same initial value and set
\[
 x(t)=\frac{y(t)}{1+\beta\int_0^t\mathbf1^{\mathsf T}y(s)\,ds}.
 \tag{\thesection-E7}\label{eq:v6-logistic-transform}
\]
Direct differentiation gives \eqref{eq:v6-ode}.  For \(q>0\), the
period matrix is strictly positive, so its Perron eigenvalue
controls every nonzero nonnegative \(y\). Both conformers become
positive at every \(t>0\), even when nucleation produces only one type.
When \(\Lambda<0\), \(y\to0\).
When \(\Lambda=0\), \(y\) remains bounded while the denominator in
\eqref{eq:v6-logistic-transform} diverges linearly.  Both give
\(x\to0\).  When \(\Lambda>0\), the leading positive Floquet mode
grows as \(e^{\Lambda t}p(t)\) with periodic \(p>0\). Dividing it by
the integral in \eqref{eq:v6-logistic-transform} gives a strictly
positive periodic limit.  To see the convergence, write
\(e^{-\Lambda t}y(t)=A p(t)+o(1)\) with \(A>0\).
The error is uniform over each period by the spectral gap and bounded
propagation within a period. After scaling the denominator by the same
exponential, delays greater than \(D\) contribute at most a constant
times \(e^{-\Lambda D}/\Lambda\). On bounded delays the error tends
uniformly to zero. The limiting denominator stays bounded away from
zero, and cancellation of \(A\) gives the periodic orbit
\(p(t)/[\beta\int_{-\infty}^t
 e^{\Lambda(s-t)}\mathbf1^{\mathsf T}p(s)\,ds]\).

For \(q>0\), put \(k=q/r\in(0,1)\) and
\(\phi(H)=\operatorname{arsinh}[k\sinh(rH)]\).  It has
\(\phi(0)=0\) and
\[
 \phi''(H)=\frac{kr^2(1-k^2)\sinh(rH)}
 {[1+k^2\sinh^2(rH)]^{3/2}}>0.
\]
Strict convexity makes \(\phi(H)/H\) strictly increasing.
Its limit at zero is \(\phi'(0)=q\), and its limit at infinity is
\(r\) since \(\phi(H)=rH+\log k+o(1)\). Hence \(\Lambda(q,H)\)
increases continuously from \(m\) to \(m-q+r\), crossing zero
exactly once when \(m<0<m-q+r\). At fixed \(H>0\), substitution
in \eqref{eq:v6-floquet} gives the limit \(m\) as \(q\downarrow0\).
For \(q\to\infty\), the same slope bounds give
\[
 0\le \Lambda(q,H)-m\le r-q=\frac{h^2}{r+q}\longrightarrow0.
\]
This proves \eqref{eq:convextreme}. At fixed \(z\), the leading
eigenvector favours its higher-yield conformer because \(h>0\).
During long epochs the composition approaches that direction before the next change.
Finally, conversion cancels from \(\dot N\).  Since each regime's
largest net replication rate is \(u\), \(\dot N\le uN-\beta N^2\),
so \(u\le0\) implies \(N\to0\).  At \(q=0\), each fixed mode has
alternating exponent \(m\), which proves the final comparison.
\end{proof}

\begin{cor}[Positive-measure emergence and selection]\label{loc:core-physical-4155}
\label{cor:v6-emergence-positive-measure}
Take gross birth rates \(a=5\), \(b=0.2\), degradation \(d=3\),
conversion \(q=0.25\), and half-period \(H=4\), with any
\(\beta>0\).  Then \(m=-0.4\), while
\(\Lambda(0.25,4)>1.19\). At \(H=1\) the same conversion law has
\(\Lambda(0.25,1)<-0.10\).  These strict inequalities continue to
hold on an open neighbourhood of the four independent fuel-uptake
rates and \(q\).  Any prior with positive density there therefore
generates the favourable chemistry with positive probability, without
choosing a reaction path after seeing the desired organisation.

Suppose several realised chemical variants share the same compartment
competition loss \(\beta N_{\rm total}\) and have positive initial
abundances.  The ratio of their total abundances equals the ratio of the totals in the corresponding
linear solutions. Use the exponents of accessible modes for reducible variants. Hence a variant with exponent \(\Lambda_1\)
outgrows any variant with smaller exponent \(\Lambda_0\) at
asymptotic exponential rate \(\Lambda_1-\Lambda_0\).  In the
displayed region, a reversible catalytic variant is therefore
favoured over either fixed-route variant in this specified competition
model, while each fixed variant collapses in isolation under alternation.
\end{cor}
\begin{proof}\label{loc:core-physical-4177}
For the two half-periods $H=1,4$, the corresponding exponents lie in $(-.10371978075,-.10371978073)$ and $(1.19619599203,1.19619599204)$, respectively. To check each endpoint $l$, compare
\[
  \frac q r\sinh(rH)\quad\text{with}\quad\sinh\!\big(H(l-m+q)\big)
\]
using monotonicity of the inverse hyperbolic sine. With $r^2=58225/10000$ the comparisons use rational arithmetic. For $x>0$ sum the terms $x^{2j+1}/(2j+1)!$ through $j=44$ and bound the tail by the first omitted term divided by $1-x^2/(92\cdot93)$. In the first sum factor out $r$ before comparing. The left interval is above the right one at each lower endpoint and below it at each upper endpoint. Matrix exponentials and their principal eigenvalues are
continuous in all reaction rates, so strict inequalities persist in
an open neighbourhood.  For multiple variants, the common density
loss cancels in each ratio under the transform
\eqref{eq:v6-logistic-transform}. Positive Floquet theory supplies
the stated exponent difference.
\end{proof}

There is also an obstruction to nucleation.  If \(\varepsilon=0\) and all
catalysts are initially absent, zero catalyst abundance is an
absorbing reaction face for every \(q,H,a,b,d\): fuel alone supplies
no missing molecule.  With the one-use precursor and competing
washout in \eqref{eq:v6-reactions}, the probability of a first
nucleation before precursor loss is exactly
\(\varepsilon/(\varepsilon+\omega)\) when the total rate is positive.
If both rates vanish there is no nucleation. A finite stochastic
compartment can still lose every catalyst after nucleation. If its
population is bounded, \(d>0\), and from every nonzero state a
finite sequence of positive-rate degradation events can remove all
active catalysts while the precursor is absent, zero is an accessible
absorbing state of the finite chain sampled once per environmental
period. Each nonzero sampled state has a positive probability of
reaching zero during a period, and finiteness makes their minimum
positive. Repeated periods therefore give eventual extinction almost
surely. The positive periodic orbit describes the deterministic limit at large population sizes and does not imply indefinite survival of an individual.

The same extinction conclusion holds without an upper cap on the integer count when the per-particle birth and conversion rates are uniformly bounded and the quadratic death term remains in force. Let $a_*$ bound births per particle and stop at time $t$ or the $j$th birth, whichever comes first. The expected initial count plus stopped births is at most $N(0)e^{a_*t}$ by integrating the birth rate and applying Gronwall's inequality. The probability of $j$ births by $t$ is at most this bound divided by $j$. All other rates are bounded before that stop, excluding explosion. Choose $K$ so that $a_*N-\beta N^2\le-1$ above $K$. With the additional stop on reaching $[0,K]$, integration of the drift bounds the mean elapsed time by the initial count. Removing both truncations monotonically gives finite mean return. At each return from above, or at a fresh start below $K$, require a sequence of losses within a period. While this sequence is followed the total rate has a common upper bound $D$. Each desired loss in a slot of duration $s$ then has probability at least $ds e^{-Ds}$, by retaining exactly that event, uniformly in the initial phase. Use slots of length $2H/K$ with integer $K\ge1$. The product gives a strictly positive lower bound independent of the trial number. If the attempt fails, let the window end and wait for a return if necessary. Iteration proves extinction almost surely.

To obtain the deterministic law on a fixed time interval $[0,T]$, take volume $V$, jumps $\ell/V$ and intensities $V\lambda_\ell(x,t)$ with the indicated first moment, so the quadratic coefficient for counts is $\beta/V$. Assume convergence in probability of the initial densities to the specified initial value. Stop on leaving a ball containing the deterministic path with positive clearance. There are finitely many channels, each bounded there in density units by some $A$ and uniformly Lipschitz in $x$ on each phase. Using unit Poisson drivers, the centred counting error divided by $V$ exceeds $\epsilon$ anywhere before the stop with probability at most $4AT/(V\epsilon^2)$ per driver by the martingale maximal inequality. The stopped integral equation and Gronwall's inequality bound the uniform error by a fixed multiple of the initial error and the sum of those errors times their jump lengths. This includes the stopping jump, so the exit probability vanishes. A single catalyst in increasing volume has initial density tending to zero. A macroscopic positive orbit then needs a separate establishment argument or an initially positive density.
Reproductive compartment lineages or a quantified metastable
lifetime are additional requirements for a finite-population claim.

The conformer population is a catalytic subsystem. Switching can confer an advantage without a prewired environmental gate. Establishing renewable self-revising continuity also requires measurements of the compartment boundary, work storage, material constraints and capacity for revision. We assume the precursor-to-catalyst reaction and both conversion channels independently of the outcome. The calculation does not derive the spontaneous assembly of a renewable reviser from generic chemistry.

Related work treats phenotypic switching and fitness in changing environments \citep{histSwitch,histSwitchTest} and the formation of catalytic sets \citep{citeRaf}. The closed form \eqref{eq:v6-floquet} quantifies the effect of switching under the stated assumptions. To distinguish SRC from matched models of switching, viability and organisational closure, one would have to track both renewal and its cost in one material lineage and identify a prediction on which the models differ.

\subsection{An exchangeable reaction-availability ensemble}\label{ext:4564}
\label{sec:v6-random-availability}

The two-conformer calculation gives a conditional phase boundary for
one chemical pair.  It does not show how likely a source chemistry is
to contain such a pair.  To test that premise without choosing a
successful pair in advance, consider \(n\) disjoint candidate
compartments, each containing an inert, one-use precursor and two
possible catalyst conformers.  Draw their reaction networks
independently before any environmental trajectory or life label is
evaluated.  For candidate \(j\), a precursor-to-catalyst channel is
available with probability \(s_n\). The two directed conformer
conversion channels are independently available with probability
\(p_n\) each.  These three Bernoulli variables are mutually
independent and exchangeable across candidates.  Conditional on
channel availability, draw the four nonnegative fuel-uptake rates
\(b_{iz}^{(j)}\) and the two positive conversion rates
\(q_{01}^{(j)},q_{10}^{(j)}\) independently from declared laws.
Use the same conditional rate laws for present channels regardless of
which other channels are available, and independent reaction clocks
across candidates.
Draw the basal nucleation and precursor-washout rates independently
from positive laws, or fix them at positive values.  Put
\[
 \eta=\mathbb E\!\left[
   \frac{\varepsilon}{\varepsilon+\omega}\right]\in(0,1],
 \tag{\thesection-R1}\label{eq:v6-nucleation-probability}
\]
the probability of nucleation before washout given availability
of the basal channel, averaged over its rate law. No rate draw is conditioned on a desired
outcome.  The shared environment still alternates in half-periods
\(H\). Candidates have no cross-feeding or cross-catalysis.

For a candidate with both conversion channels, let
\[
 A_z=\begin{pmatrix}
 b_{0z}-d-q_{01}&q_{10}\\
 q_{01}&b_{1z}-d-q_{10}
 \end{pmatrix},\qquad
 \Lambda=\frac{1}{2H}\log\rho(e^{A_1H}e^{A_0H}),
 \tag{\thesection-R2}\label{eq:v6-general-floquet}
\]
and let \(\lambda_i=(b_{i0}+b_{i1})/2-d\) be the exponent of
fixed conformer \(i\).  Define the \emph{retrospective favourable-rate
event}
\[
 \mathcal R=\{\lambda_0<0,\ \lambda_1<0,\ \Lambda>0\},
 \qquad \vartheta=\Pr(\mathcal R\mid
   \text{both conversion channels available}).
 \tag{\thesection-R3}\label{eq:v6-good-rate-event}
\]
If the conditioning event has zero probability, use the probability
of \(\mathcal R\) under the specified draw for two present channels
as \(\vartheta\). This event is computed from reaction laws after sampling them. It
does not enable or disable a reaction.  The strict inequalities in the numerical example of Corollary~\ref{cor:v6-emergence-positive-measure} and continuity
show \(\vartheta>0\) when \(H=4\), \(d=3\) and the independent rate laws have
positive density near that point.  At the symmetric point,
\eqref{eq:v6-general-floquet} reduces to
\eqref{eq:v6-floquet}.

\begin{thm}[Exact availability threshold and a region of impossibility]\label{loc:core-physical-4291}
\label{thm:v6-random-availability}
Let \(G_n\) be the event that at least one of the \(n\)
independent candidates has an available basal channel, both
conversion channels, a rate draw in \(\mathcal R\), and an actual
nucleation before precursor washout.  Then
\[
 \Pr(G_n)=1-\left(1-s_np_n^2\eta\vartheta\right)^n.
 \tag{\thesection-R4}\label{eq:v6-availability-probability}
\]
If \(L_n=ns_np_n^2\), with \(\eta\vartheta>0\) fixed,
\[
 \Pr(G_n)\longrightarrow
 \begin{cases}
 0,&L_n\to0,\\
 1-e^{-\eta\vartheta\ell},&L_n\to\ell\in(0,\infty),\\
 1,&L_n\to\infty.
 \end{cases}
 \tag{\thesection-R5}\label{eq:v6-availability-threshold}
\]
For fixed \(s_n=s>0\), the conversion-edge availability scale is
\(p_n\asymp n^{-1/2}\).  If \(\sqrt{ns_n}\,p_n\to0\) (equivalently \(p_n=o((ns_n)^{-1/2})\) when \(s_n>0\)), the probability
of even one bidirectionally switchable nucleated pair tends to zero,
regardless of the kinetic-rate law.  If \(\vartheta=0\), no favourable
pair appears at any \(n\), even when all channels are available.
Finally, under \(\lambda_0,\lambda_1<0\), one-way conversion cannot
make \(\Lambda>0\). Achieving positive growth in this two-mode system under those conditions requires both directions of conversion.
\end{thm}
\begin{proof}\label{loc:core-physical-4320}
For a fixed candidate, the three independent availability draws
give joint probability \(s_np_n^2\). Given all three channels,
the independent kinetic draw passes the favourable-rate test
with probability \(\vartheta\). Given both availability and a
favourable draw, the independent basal and washout clocks give
nucleation probability \(\eta\) after averaging over their rates.
The chain rule thus gives \(s_np_n^2\vartheta\eta\). If a preceding event has zero probability, the intersection is empty
up to a null set and the product is zero as well.
Independence across candidates gives \eqref{eq:v6-availability-probability}.
For finite \(\ell\), the per-candidate probability tends to zero,
so \((1-\eta\vartheta L_n/n)^n\to e^{-\eta\vartheta\ell}\).
The zero and infinite cases follow from the union bound and
\((1-x)^n\le e^{-nx}\), respectively.

If at most one directed conversion channel is present, each
\(A_z\) is triangular in the same orientation.  Its period-matrix
diagonal multipliers are
\(e^{2H(\lambda_i-q_{i,1-i})}\), where an absent edge has
\(q_{i,1-i}=0\).  Their exponents do not exceed the two negative
fixed-mode exponents.  Hence the spectral radius is below one and
\(\Lambda<0\).  This also proves the structural impossibility result
independently of the distribution of available rates.
\end{proof}

The event \(G_n\) certifies a nucleated chemistry in the positive
\emph{deterministic} growth region. It does not assert that a
single stochastic molecule survives early loss.  We can nevertheless bound the probability of reaching a given population size without presupposing a successful reaction path.  Let \(\mathcal R_\delta\subset\mathcal R\) be a closed
rate box around the strict example in Corollary~\ref{cor:v6-emergence-positive-measure}, with probability
\(\vartheta_\delta>0\) under the independent rate laws.  Choose it
small enough that every birth rate is between
\(b_{\min}>0\) and \(b_{\max}<\infty\), and both conversion rates
are at most \(q_{\max}\).  At active population size \(j\), while
all catalysts are \(C_0\), the next chemical event is a \(C_0\)
replication with conditional probability at least
\[
 c_j=\frac{b_{\min}}
 {b_{\max}+d+q_{\max}+\beta j}.
 \tag{\thesection-R6}\label{eq:v6-birth-step-bound}
\]
This bound holds during either environmental regime, since the
birth-rate bounds cover both, and the next chemical event occurs
almost surely. The quadratic loss models the space constraint here. Any additional hard cap must permit each replication up to \(K\). Starting with a \(C_0\) nucleus, a run of
\(K-1\) replications before any loss or conversion reaches size
\(K\).  We use this event only to bound the probability. It imposes no reaction rule or control action on the system.

\begin{cor}[Lower bound on the probability of reaching a given population size]\label{loc:core-physical-4366}
\label{cor:v6-foothold}
For each fixed integer \(K\ge2\), let \(F_{n,K}\) be the event
that at least one candidate with rates in \(\mathcal R_\delta\)
reaches \(K\) catalysts before losing its founding lineage.  Then
\[
 \Pr(F_{n,K})\ge
 1-\left(1-s_np_n^2\eta\vartheta_\delta
  \frac12\prod_{j=1}^{K-1}c_j\right)^n.
 \tag{\thesection-R7}\label{eq:v6-foothold-bound}
\]
For fixed \(K\) and a fixed rate prior covering the box, the same
\(ns_np_n^2\) threshold controls this positive lower bound.  This
is a finite-size establishment event, not a claim of infinite
survival. After the one-use precursor is gone, a bounded stochastic
compartment with a route to total catalyst loss eventually becomes
inactive almost surely.
\end{cor}
\begin{proof}\label{loc:core-physical-4384}
An available precursor nucleates before washout with probability
\(\eta\) and produces \(C_0\) with probability \(1/2\).  At each
state with \(j\) copies of \(C_0\) and no \(C_1\), the desired
replication rate is at least \(b_{\min}j\). The total competing
chemical-event rate is at most
\((b_{\max}+d+q_{\max}+\beta j)j\).
The same ratio lower bound applies if the external regime changes
before the next chemical event, since it holds at every time. Indeed, the density of the desired first event is at least \(c_j\) times the total first-event density because both rates are multiplied by the same no-event probability. Integrate over the almost surely finite waiting time.
The product of \(K-1\) conditional lower bounds gives the stated
single-candidate probability.  Independence of the disjoint
candidate reactors yields \eqref{eq:v6-foothold-bound}.
\end{proof}

This ensemble adds an occurrence probability and an explicit
\(n^{-1/2}\) motif-availability scale to the conditional switching
phase diagram.  The scale follows from counting independent trials.
The ensemble still assumes a possible precursor reaction and a
chemical class containing two conformers and their directed
conversion reactions.  The random draw decides whether those
channels exist and what their rates are. It does not derive their
possibility from generic quantum chemistry.  Moreover, the result
concerns a catalytic subsystem in an externally bounded reactor.
It does not establish a self-maintained compartment, a reviser that is consumed and regenerated, a complete same-lineage SRC
organisation, or a consciousness transition.  The calculation does not establish that the predictions differ from those of the random catalytic sets of \citet{citeRaf} or the switching model of \citet{histSwitch}.

\subsection{Random reaction templates with a consumed and restored reviser}\label{ext:4748}
\label{sec:v7-random-renewable-organization}

An elementary catalytic-mode model lets a conformer change without
permanently consuming a separate
revision component.  Here a broader set of explicitly specified reaction rules can assemble a membrane, a fuel-uptake cofactor,
and a material catalyst that is \emph{consumed} by a cofactor change
and later regenerated.  Every possible channel in the grammar is
sampled before any organisation is identified.  No species is
designated as the successful harvester, membrane repairer, cofactor
installer, or reviser.

There are \(n\ge9\) material sites \(I_i/A_i\), one membrane site with raw and active forms \(M/B\), one cofactor with a raw form and two installed states \(R/C_0/C_1\), an integer on-board work store
\(e\in\{0,\ldots,E\}\), and waste and accepted-fuel counters.
The environment \(z\in\{0,1\}\) flips at a positive rate
independent of the material state.  Initially every site is
inactive, the membrane and cofactor are raw, \(e=0\), and a single-use precursor \(P\) is present.  A seed identity \(s\) is
drawn uniformly before the reaction graph.  The basal reaction \(P+I_s+F_0\to A_s+W\) is available with probability
\(s_0\). Given availability, let \(\eta>0\) be the probability
of first nucleation before washout or any other competing
termination, including dispersal if operative at this stage.
This initial competition is independent of the remaining template draws.

The following \emph{generic reaction templates} are sampled
independently.  Each present channel has a strictly positive finite
rate drawn independently of the other channels.  An ordered
catalytic activation \(A_i+I_j+F_A\to A_i+A_j+W\), \(i\ne j\),
exists with probability \(p_n\), and is enabled only while
\(B=1\).  An active species \(A_i\) catalyses
\(A_i+M+F_B\to A_i+B+W\) with probability \(r_n\).
For each \(i,c\), the installation reaction
\(A_i+R+F_C\to A_i+C_c+W\) exists with probability \(t_n\).
For each \(i,c\), the cofactor conversion
\[
 A_i+C_c+e^{\rho}\longrightarrow I_i+C_{1-c}+W,
 \qquad \rho\in\mathbb N_{>0},\quad E\ge\rho+1,
 \tag{\thesection-J1}\label{eq:v7-consumed-reviser}
\]
exists with probability \(q_n\).  It costs \(\rho\) units from
the on-board store and consumes the active catalyst \(A_i\).
The same physical templates are sampled for both cofactor
directions. No rate refers to the current environmental optimum.
Each \(A_i\) can catalyse work uptake with probability \(h_n\).
The four cofactor--environment uptake compatibilities
\(U_{cz}\in\{0,1\}\) are independently Bernoulli\((f)\),
\(0<f<1\).  If \(A_i,B,C_c\) are present,
\(U_{cz}=1\), and \(e<E\), the fuel-paid uptake channel
\(A_i+B+C_c+F_z\to A_i+B+C_c+e+W\) is enabled.
Each active catalytic site and the active membrane have positive
degradation rates to their raw forms, and exposed pre-membrane material has a positive dispersal
hazard.  These hazards compete with assembly and repair. The reaction rules do not test whether a desirable core has formed.

Each channel has an explicit work balance.  Give
each \(A_i\), the active membrane \(B\), and the installed
cofactor one unit of material free-energy content, with \(C_0\)
and \(C_1\) equal in that content.  A fuel packet for nucleation,
catalytic activation, membrane formation, installation, or uptake
has exergy at least two work-equivalent units.  It contributes one
unit to the indicated active component or store, and the rest to
waste.  Conversion \eqref{eq:v7-consumed-reviser} removes
\(\rho\) stored units and one active catalyst and exports
\(\rho+1\) units to waste.  Decay of an active site exports its
one unit. At dispersal the remaining stored content is exported. Consequently every trajectory obeys
\[
 e+\sum_{i=1}^{n}\mathbf1_{A_i}+\mathbf1_B
  +\mathbf1_{C\ne R}+w-\sum_k F_kN_k=\text{constant},
 \tag{\thesection-J2}\label{eq:v7-ledger}
\]
where \(F_k,N_k\) are the independently calibrated packet exergies
and accepted counts. Each site has total occupancy one across
its forms, \(I_i/A_i\) for a catalytic site, \(M/B\) for the membrane
and \(R/C_0/C_1\) for the cofactor. This accounting does not assert that a particular
biochemistry realises the template grammar.

Call a realised network \emph{structurally renewable across the two
regimes} if there is a positive-rate reaction path from the passive
state to a core with all \(A_i\) active, \(B=1\),
\(C_0\) installed, \(e=E\), and \(z=0\), followed by an
endogenous membrane repair, a fuel-paid \(C_0\to C_1\) change
after a \(z=0\to1\) transition, regeneration of the consumed
\(A_i\), recharge of the work store, and the analogous return
after \(z=1\to0\).  From the full core, each single inactive
\(A_i\) and the membrane can also be restored by a fuel-paid
same-lineage reaction path.  Every new organisational component must be
produced by a descendant of the basal \(A_s\).  This predicate is
checked after sampling. The reactions never test it.  It asserts
the availability of return paths for arbitrary finite numbers of
transitions, not a probability-one infinite trajectory.

\begin{thm}[Untargeted assembly and renewable-return paths]\label{loc:core-physical-4507}
\label{thm:v7-assembly-renewal}
Assume the random-template chemistry above and let \(n\ge9\).
If \(p_n\ge4\log n/n\), then the probability over reaction-law
draws and first nucleation that the realised network is
structurally renewable is at least
\begin{align}
 L_n={}&s_0\eta f^2(1-f)^2
 \left(1-\frac{2}{n-1}\right)
 r_n\bigl[1-(1-r_n)^{n-1}\bigr]\notag\\
 &\times\bigl[1-(1-t_n)^n\bigr]^2
 \bigl[1-(1-h_n)^n\bigr]
 \bigl[1-(1-q_n)^n\bigr]^2.
 \tag{\thesection-J3}\label{eq:v7-ensemble-lower-bound}
\end{align}
In particular, when \(s_0\eta>0\), \(f\in(0,1)\),
\(r_n\to r>0\), and \(nt_n,nh_n,nq_n\to\infty\), the
lower bound has positive limit
\(s_0\eta f^2(1-f)^2r\).  Conditional on any law in the
certified event, every prescribed finite number of alternating
environmental transitions and complete reviser-restoration cycles
has a positive-probability same-lineage reaction path.

The boundary cases give exact obstructions for this grammar.
If \(s_0=0\) or \(\eta=0\), the passive start cannot generate
an active species. Without an enabled basal channel the all-inactive
face is invariant. If
\(nq_n\to0\), the probability of direct cofactor conversion being available in both directions tends to zero, regardless of fuel supply.  If
\(p_n\le(\log n-a_n)/n\) for \(a_n\to\infty\), the chance that
the \emph{full-\(n\)} organisation can restore every one-hit
loss tends to zero.  These last two obstructions do not rule out
smaller organisations built from a subset of species.
\end{thm}
\begin{proof}\label{loc:core-physical-4539}
Let \(G\) be the directed catalytic-activation graph on the
\(n\) active species.  At the stated \(p_n\), the standard
directed cut union bound gives
\(\Pr(G\text{ strongly connected})\ge1-2/(n-1)\): for a
nonempty proper vertex set \(S\), the chance of no edge from
\(S\) to its complement is
\((1-p_n)^{|S|(n-|S|)}\).  Every directed graph that lacks strong connectivity has such a set.  For \(k=|S|\le n/2\),
\(k(n-k)\ge kn/2\) and \(\binom nk\le n^k\), so the
cut union bound is
\[
 \Pr(G\text{ not strongly connected})
 \le2\sum_{k=1}^{\lfloor n/2\rfloor}
       \binom nk(1-p_n)^{k(n-k)}
 \le2\sum_{k=1}^{\infty}
       (ne^{-p_nn/2})^k
 \le\frac{2}{n-1}.
\]
The middle expression counts the central cut twice when \(n\) is even.
The last inequality uses \(p_n\ge4\log n/n\), hence
\(ne^{-p_nn/2}\le1/n\).  Strong connectivity implies that the seed can
catalytically activate every species after membrane formation and
that any single consumed \(A_i\) can be regenerated by an
already active in-neighbour.

Require the seed itself to have a membrane-formation reaction and
at least one other species to have one.  This has probability
\(r_n[1-(1-r_n)^{n-1}]\), independent of \(G\).  Require
an installer for each \(C_c\), at least one work-uptake catalyst,
and a conversion catalyst in each direction. Their independent
probabilities are the three remaining bracketed factors in
\eqref{eq:v7-ensemble-lower-bound}.  Require
\(U_{00}=U_{11}=1\), \(U_{01}=U_{10}=0\), which has probability
\(f^2(1-f)^2\).  We identify this compatibility pattern retrospectively from four exchangeable Bernoulli draws. The pattern supplies no instruction to the cofactor.  Multiplying
these independent law events and the basal-channel/nucleation
probability proves \eqref{eq:v7-ensemble-lower-bound}.

After the first nucleation, allow a flip into \(z=0\) if needed.
Use \(A_s\) to form \(B\), follow
a directed out-tree of \(G\) to activate every \(A_i\), install
\(C_0\), and use a present harvester to charge the store to
\(E\).
The seed and all subsequently activated species have
the required descendant ancestry. A single membrane lesion
\(B\to M\) can be repaired by an active membrane catalyst
before dispersal.  After an environmental flip, choose a
present \(C_0\to C_1\) conversion.  It consumes one \(A_i\)
and \(\rho\) store units but leaves positive stored work since
\(E\ge\rho+1\).  Because all other \(A_j\) remain active,
strong connectivity enables an activation reaction restoring
\(A_i\) from an active in-neighbour, paid by a fuel packet.
The installed cofactor is now compatible with \(z=1\), so a
harvester can recharge the \(\rho\) work units.  The reverse
conversion and restoration follow after the next environmental
flip.  The same fully active, charged state is restored, and this
finite reaction word can be repeated any specified number of
times.  Every chosen event has positive rate and the total
competing rate is finite, including degradation, dispersal, and
untimely conversions.  Thus each finite word has strictly positive
probability.  This argument uses the particular sequence only to prove existence. The transition law does not prescribe it.

Without basal activation, no active species can arise.  By a
union bound, the probability of at least one conversion edge in
each direction is at most \((nq_n)^2\), giving the low-\(q_n\)
obstruction.  
This bound concerns the two direct conversion channels. If the installed cofactor can return to raw material, an available installer for each regime permits release and funded reinstallation after every regime change without a direct switch. Such a return uses its own fuel and leaves no mark of reviser consumption.
For full-\(n\) one-hit restoration, every nonseed species must have an incoming catalytic edge.  Those
indegree events use disjoint ordered-edge sets, so their joint
probability is
\([1-(1-p_n)^{n-1}]^{n-1}\), which tends to zero
under the displayed low-\(p_n\) condition.  These are
structural failures, independent of kinetic fine-tuning.
After the one-use precursor is gone, the seed too needs an incoming edge for a single loss at full support. In this activation grammar an incoming edge at every vertex is sufficient for those separate one-hit repairs with the remaining sites active and fuel available. The vertex being restored has an active predecessor on the chosen edge. Thus the exact graph probability for this particular repair test is $[1-(1-p_n)^{n-1}]^n$. Assembly from a seed additionally requires reachability and therefore defines a different event on the graph.
\end{proof}

The certified event also gives limited diagnostic return paths:
with all \(A_i\) and \(B\) intact in a fixed regime, an
isolated store depletion to \(e=0\) can be reversed by uptake
when \(C_z\) remains installed.  If the installed cofactor
instead degrades to raw \(R\), a sampled installer for \(C_z\)
can reconstitute it, followed by uptake.  These are positive-rate
paths when the catalysts are intact, not guarantees under arbitrary
combined damage or finite environmental deadlines.  They also
expose an important limitation: cofactor loss followed by
reinstallation could change the route without using the
consumable conversion \eqref{eq:v7-consumed-reviser}.
The theorem proves that a consumed reviser \emph{can} be restored
within a continuing organisation, not that this reviser is the
only possible route-change mechanism or is selected in actual
trajectories.  A matched comparison must charge and test every
available alternative route.

\begin{cor}[Finite-compartment extinction despite renewable paths]\label{loc:core-physical-4633}
\label{cor:v7-finite-extinction}
Suppose the post-nucleation compartment has a finite sufficient Markov state space (cumulative accounts may be omitted when they affect neither rates nor the target),
the one-use precursor has been consumed, and every active \(A_i\)
has a positive degradation rate in every regime.  Then, from any
post-nucleation state, the hitting time of the all-\(A\)-inactive
face or the absorbing state of dispersal is almost surely finite and has finite mean. Count a dispersal that precedes the last degradation as a terminal loss.  In particular,
structural renewability in Theorem~\ref{thm:v7-assembly-renewal} does not imply positive probability
of one compartment's infinite survival under these hazards.
\end{cor}
\begin{proof}\label{loc:core-physical-4644}
From a state with \(k\ge1\) active species, there is a finite
sequence of \(k\) degradation events, with no intervening
activation or basal reaction, that reaches the all-inactive face.
Every prescribed event has positive rate.  With the precursor
gone, activation requires an active catalyst, so the face is
closed to further activation. Let \(\tau\) be the time to this
face or dispersal. From every state outside their union, the
prescribed degradations can all occur within one time unit with
positive probability, by assigning them successive time slots and
excluding competitors. Finiteness gives a common lower bound
\(p>0\) over all these starting states. The Markov property gives
\(\Pr(\tau>j)\le(1-p)^j\) for every integer \(j\ge0\). Thus
\(\tau\) is almost surely finite and \(\mathbb E\tau\le1/p\).
\end{proof}

Three claims must be distinguished in Theorem~\ref{thm:v7-assembly-renewal}.
First, \eqref{eq:v7-ensemble-lower-bound} bounds from below the
joint probability of the sufficient reaction-law conditions and
first nucleation. Second, on this event the seed has a
\emph{reachable assembly path}. Third, every
finite transition count has a \emph{renewable return path} in
which the consumed reviser and spent work are replenished by the
same descendant-supported organisation.  None of these yields a
uniformly positive lower bound on the actual probability of
assembly as \(n\to\infty\), much less an infinite-survival
probability.  If the selected reaction and environmental-flip
rates lie in
\([\lambda_*,\lambda^*]\) and the total exit rate along a
specified \(N\)-cycle witness is at most \(\Lambda_{n,N}\), its
path probability is bounded below by
\((\lambda_*/\Lambda_{n,N})^{L(n,N)}\) for the finite
number of specified events.  The witness used above has
\(L(n,N)=n+E+4+2N(\rho+3)\): seed, membrane formation,
\(n-1\) catalytic activations, cofactor installation,
\(E\) charges, a membrane damage--repair pair, and two
flip--revision--catalyst-repair--recharge sequences per cycle. The count assumes an initial regime matching the prescribed target. Add one event if an initial flip to zero is needed. Conditional on the opening nucleation, omit its event from the count.
This bound can shrink
rapidly with \(n,N\).  With positive degradation and an
absorbing all-inactive state, finite bounded compartments may
eventually fail almost surely despite structural renewability.

The choice of templates is a substantive assumption. The templates permit basal nucleation, autocatalytic activation,
membrane formation, cofactor installation, cofactor conversion,
and fuel uptake. Independent Bernoulli draws decide which
species realise those roles.  The analysis does \emph{not} derive these templates from unconstrained quantum chemistry or establish that
a successful organisation is likely to form within a finite
physical time.  The strong-connectivity and edge-availability
calculations are standard random-graph combinatorics.  Random
autocatalytic-set theory already studies related occurrence
questions \citep{citeRaf}. Selection for switching has both theoretical and experimental precedents \citep{histSwitch,histSwitchTest}.
Two questions remain open. Does the cost of regenerating the reviser yield a prediction beyond those of the same frameworks with matched physical states? Under independently measured reaction rates, can establishment or lineage reproduction retain a probability bounded away from zero?

\subsection{From sampled chemistry to a reproducing compartment lineage}\label{ext:5039}
\label{sec:v8-establishment}

Corollary~\ref{cor:v7-finite-extinction} shows why a feasible finite reaction path cannot establish indefinite continuity of a degrading compartment with bounded resources. Reproduction changes what must persist. A parent may disappear while an ancestral chain of daughters continues. We compute the mean number of daughters that complete assembly from the parent's recharge and death rates and the daughter's first-passage probability in the sampled chemistry.

The preceding reaction templates fix the site totals in one compartment and contain no rule for transferring material between compartments. A descendant compartment is therefore unreachable under those rules alone. We introduce a separate budding reaction.

Independently of every sampled reaction draw, let each catalytic species
\(A_i\) receive a possible budding template with Bernoulli
availability \(\ell_n\) and a positive rate if available.  A
physically present template can package a copy of \(A_i\) in a
raw daughter compartment while retaining the parental catalyst.
Its enabling conditions are the parental membrane \(B\) and a
fully charged work store \(e=E\), not a life label or a test of
whether the daughter will succeed.  The parent spends one stored
work unit and a unit of passive feedstock becomes one active
daughter catalyst.  In compartment notation the selected channel is
\[
 (A_i,B,e_p=E)_{\rm parent}+I_i^{\rm raw,daughter}
 \longrightarrow
 (A_i,B,e_p=E-1)_{\rm parent}+A_i^{\rm daughter}.
\]
The daughter receives one full raw site inventory
\((I_1,\ldots,I_n,M,R)\) from a measured passive
material reservoir. Its \(I_i\) becomes the seed \(A_i\),
and it receives no independent precursor \(P\).
The raw daughter is a transient microcompartment that localises the seed with a positive dispersal hazard. Its active,
stabilising membrane \(B\) has yet to form.  Supplying arbitrarily
many such raw microcompartments and site inventories is an
explicit environmental premise.  Their material is feedstock,
not an already assembled organisation.  The
parental \(A_i\) supplies the production ancestry edge for the
daughter's active seed.  Ancestry means a required causal
catalyst-to-product link, not conservation of the same atoms.
The seed is localised in the raw daughter but remains subject to
degradation and dispersal.  The parent and daughter stores, accepted fuel packets,
and waste counters obey the joint balance \eqref{eq:v7-ledger}:
one parental stored unit is converted to the daughter seed's one
unit of active material free energy, while every later daughter
assembly and revision reaction accepts and accounts for its own
packets.  No daughter is completed by the budding event alone.

On the favourable sampled \emph{template} event, before resolving the
first stochastic basal nucleation outcome, the original seed
species \(s\) has a membrane-formation reaction.  Require its
independently sampled budding template to be present. This
multiplies the template-event probability by \(\ell_n\).
The actual first-nucleation probability is included later in
\(h_{\mathcal C}\), so it is counted once.  A raw daughter
receiving \(A_s\)
can follow the same internal route: form \(B\), catalytically
activate the other \(A_j\), install the cofactor matching its
local regime, and charge its store to \(E\).  Let \(D\) denote
the set of transient physical states before the daughter reaches the fully active matched core, disperses irreversibly or loses all active catalysts.  For the actual daughter reaction generator restricted to
\(D\), write \(Q_D\) for its killed generator and \(b_D\) for
the vector of exit rates into the qualifying core.  Finiteness of the state space and positive degradation rates ensure that the daughter leaves the transient set almost surely.  Its \emph{derived}, chemistry-specific qualification
probability from a budded seed \(x_d\) is
\[
 \sigma_{\mathcal C}(x_d)
   =\bigl[(-Q_D)^{-1}b_D\bigr]_{x_d}.
 \tag{\thesection-K1}\label{eq:v8-daughter-hitting}
\]
The first-passage calculation for the killed chain determines the daughter's success probability. Suppose each desired event on
the sampled path has rate at least \(\lambda_*\) and the total exit rate,
including that event, is at most \(\Lambda_*\). Then for either initial
regime,
\[
 \sigma_{\mathcal C}(x_d)\ge
 \left(\frac{\lambda_*}{\Lambda_*}\right)^{n+E+1}>0.
 \tag{\thesection-K2}\label{eq:v8-daughter-path-bound}
\]
The exponent counts membrane formation, \(n-1\) catalytic
activations, cofactor installation, and \(E\) fuel-paid charges.
The bound can vanish rapidly as network size grows.  Daughters
occupy separate compartments with independent packet supply,
reaction clocks, and local environmental processes after budding.
A shared global environment is a different branching model.

The corresponding passive-to-parent establishment probability is
also a killed-chain hitting probability: with \(Q_0\) the
transient generator before the first fully active, matched and charged core and \(b_0\)
its core-entry rates, counting precursor washout without nucleation
as failure,
\(h_{\mathcal C}=[(-Q_0)^{-1}b_0]_{x_{\rm passive}}>0\)
on the certified sampled path event.  It includes basal nucleation
and can be very small.

For an established parent with finitely many states, let the transient set \(S\) record the full physical state, including work, membrane, cofactor,
active catalysts, and regime.  Kill the parent on irreversible
dispersal or entry into the all-\(A\)-inactive face. Both remove
its ability to make active descendants in this grammar.  Let
\(Q_P\) be this actual post-establishment killed generator.
A budding event is counted at physical rate
\(\beta(x)\), changes the parent's resource state according to
its ledger, and starts a daughter with qualification probability
\(\sigma_{\mathcal C}(x)\) given by a daughter generator of the
form \eqref{eq:v8-daughter-hitting}.  Conditional independence
of daughter compartments gives the exact expected number of
daughters produced before parental failure that eventually qualify, including daughters that qualify after that failure,
\[
 m_{\mathcal C}(x)
 =\mathbb E_x\!\left[
   \int_0^{T_P}\beta(X_t)\sigma_{\mathcal C}(X_t)\,dt
   \right]
 =\bigl[(-Q_P)^{-1}(\beta\odot\sigma_{\mathcal C})\bigr]_x.
 \tag{\thesection-K3}\label{eq:v8-parent-resolvent}
\]
For several budding channels \(j\), set \(\beta(x)=\sum_j\beta_j(x)\) and \(\beta(x)\sigma_{\mathcal C}(x)=\sum_j\beta_j(x)\sigma_j(x)\), with zero reward at zero intensity. Conditional on the parent state, this sum times \(dt\) gives, to first order, the expected number of buds that eventually qualify. Integration against the killed occupation matrix gives the identity. Marked budding transitions remain in \(Q_P\), since they change
the parent's work store.  Equation~\eqref{eq:v8-parent-resolvent}
is the exact reward identity for this compartment process. It expresses the mean number of completed daughters in terms of physical rates and assembly probabilities.

A branching process that bounds the population from below gives a sufficient condition for survival. Start a parent in a fully charged core \(F\).
Select one physically present budding channel with rate at least
\(\beta>0\).  After budding, the parent enters state \(D\) with one fewer unit of stored work. Select a compatible fuel-uptake reaction that
recharges it at rate at least \(g>0\).  Treat every other
reaction, including degradation, untimely conversion, membrane
loss, and environmental change, as immediate parent death.
The constant \(\beta\) and \(g\) clocks are obtained by
thinning their actual physical channel clocks.  Excess events
from those same channels are also discarded and counted as
virtual death.  If the \emph{total} rate of all discarded
physical events is at most
\(\delta>0\) in either state, add an independent extra killing
clock as needed to make the lower process's death rate exactly
\(\delta\).  Daughter qualification can be thinned to a common
lower probability \(\sigma>0\) from \eqref{eq:v8-daughter-hitting}
for the two local regimes. Use the same bounds on the retained rates and the discarded rate in both qualifying regimes. Given success of a daughter whose conditional qualification probability is \(p\), retain it with probability \(\sigma/p\) using an independent draw. These choices discard real paths and
offspring, so a lineage surviving in the lower process also
exists in the original chemistry under the stated independent
compartment coupling.

\begin{thm}[Fuel-paid branching establishment threshold]\label{loc:core-physical-4852}
\label{thm:v8-branching-establishment}
Under the sampled-template and independent-compartment conditions
above, let
\[
 a=\frac{\beta}{\beta+\delta},\qquad
 b=\frac{g}{g+\delta},\qquad 0<a,b<1.
\]
In the lower process, the number of budding attempts by a parent before failure has
probability generating function
\[
 F(s)=\frac{1-a+a(1-b)s}{1-ab s}.
 \tag{\thesection-K4}\label{eq:v8-attempt-pgf}
\]
The number of \emph{qualified} daughter cores has generating
function \(\Psi(s)=F(1-\sigma+\sigma s)\) and mean
\[
 M=\frac{a\sigma}{1-ab}
  =\frac{\sigma\beta(g+\delta)}
   {\delta(\beta+g+\delta)}.
 \tag{\thesection-K5}\label{eq:v8-branching-mean}
\]
In the lower process, the descendant lineage has positive probability of continuing indefinitely exactly when \(M>1\).  Its conditional
survival probability from one qualified parent is then
\[
 y=1-q
 =\frac{a\sigma+ab-1}{ab\sigma}>0,
 \tag{\thesection-K6}\label{eq:v8-branching-survival}
\]
where \(q\) is the smallest fixed point of \(\Psi\).
Consequently, a chemistry sampled on the favourable template event,
with a present seed-species budding template, has positive
same-lineage continuation probability from a passive state if
the physically measured \(\beta,g,\delta\) and derived daughter
probability \(\sigma\) satisfy \eqref{eq:v8-branching-mean}
with \(M>1\).  If the passive-to-parent establishment
probability is \(h_{\mathcal C}>0\), the original chemistry's
lineage survival probability is at least
\(h_{\mathcal C}y\).
If \(M\le1\), the lower process dies out almost surely.
This alone does not prove that the full chemical process dies,
since the lower process discarded potentially helpful reactions.
\end{thm}
\begin{proof}\label{loc:core-physical-4897}
In state \(F\), the next selected event is a bud with probability
\(a\) and death otherwise.  In state \(D\), the next selected
event is recharge with probability \(b\) and death otherwise.
Let \(F(s)\) and \(D(s)\) be the budding-count generating
functions from those states.  First-step conditioning gives
\(F(s)=1-a+a sD(s)\) and \(D(s)=1-b+bF(s)\), whose solution gives
\eqref{eq:v8-attempt-pgf}.  Each budded daughter's subsequent
reaction clocks and fuel supply are independent, and it
qualifies with probability at least \(\sigma\).  Independent
thinning gives \(\Psi(s)\) and differentiation yields
\eqref{eq:v8-branching-mean}.

For a fixed sampled law, the retained qualified descendants form a one-type
Galton--Watson process. The probabilities of extinction by
generation \(j\) are the iterates of \(\Psi\) from zero. By
monotonicity and continuity they increase to its least fixed
point \(q\) in \([0,1]\). Substituting \(q=1-y\) yields
\(y[a\sigma+ab-1-ab\sigma y]=0\). If \(M\le1\), only \(y=0\)
is admissible and the lower process dies out almost surely.
If \(M>1\), the second root is positive and less than one
since \(1-ab-a\sigma+ab\sigma\ge1-a>0\). It corresponds to
the smaller fixed point and gives the positive survival
probability in \eqref{eq:v8-branching-survival}.
Every budding event produces an active seed descended from
the parent, and every qualified daughter is assembled from its
catalytic descendants through paid reactions.  Because a daughter is killed when all catalysts become inactive and receives
no independent precursor, at least one descendant active
catalyst remains along every qualifying path.  Therefore an
infinite qualified family tree contains an infinite path of descendant-supported organisational continuity. Each node has finitely
many offspring almost surely.  At fixed finite \(n\), bounded
per-compartment rates also prevent this path from accumulating
infinitely many bud and assembly events in finite time.
Starting with one compartment, the total rate after \(j\) events
is at most \(L(1+j)\) for a finite constant \(L>0\).
The holding times therefore dominate independent exponentials with
these rates. Their sum diverges almost surely since the Laplace
transform of the partial sums at one is
\(\prod_{j<k}L(1+j)/(1+L(1+j))\to0\).  The lower process uses
only a subset of physical channels and adds killing, so under the coupling, its survival implies survival of the actual chemical lineage.
Qualified daughter assembly may finish after the parent has
died. Its separately localised active-descendant chain
persists during that interval.  Conditional on a fixed favourable sampled chemistry,
the strong Markov property at the first charged core and
independent daughter niches give the final
\(h_{\mathcal C}y\) bound.
\end{proof}

Using only bounds on observed reaction clocks, equations
\eqref{eq:v8-daughter-path-bound} and
\eqref{eq:v8-branching-mean} give the explicit sufficient
certificate
\[
 \frac{\beta(g+\delta)}{\delta(\beta+g+\delta)}
 \left(\frac{\lambda_*}{\Lambda_*}\right)^{n+E+1}>1.
\]
It is conservative because it ignores every daughter assembly
route except one and every parent recovery route except one.

\begin{cor}[Two physical obstructions]\label{loc:core-physical-4951}
\label{cor:v8-no-go}
If no budding template is available to any active species and
there is no exogenous immigration, the sampled finite-compartment
extinction result applies to every initially present
compartment. Finitely many such compartments cannot support an
infinite descendant lineage.  If the total initial store plus
all future imported fuel exergy for the entire spatial system
is finite, the joint ledger permits only finitely many
\emph{qualified} daughters, so indefinite descendant
continuation is impossible even with favourable reaction
topology.  In the exact two-state parent class, \(M\le1\)
also gives almost-sure lineage extinction. In the full sampled
chemistry it is only a failed sufficient certificate.
\end{cor}
\begin{proof}\label{loc:core-physical-4966}
Without budding, each bounded degrading compartment reaches
the all-inactive face or disperses almost surely by Corollary~\ref{cor:v7-finite-extinction}.  The maximum of finitely many such lifetimes is finite almost surely.  The work ledger charges a
positive \emph{irreversibly dissipated} work amount to each
qualified daughter: even its first fuel-paid membrane-formation
step exports at least one work-equivalent unit to waste.  The
nondecreasing waste counter and finite total exergy therefore
bound the number of completed daughters. In particular every new
daughter needs a fresh membrane packet of exergy at least two,
so even initial material credits cannot remove this obstruction.  Merely transferring
one stored unit to a budded seed would not establish this
finite-exergy obstruction, since reversible transfer can in
principle be recycled.  The last assertion is the branching
extinction criterion applied to the exact two-state process.
\end{proof}

The theorem closes one gap left by a bare positive path: for
specified chemical clocks, it gives a positive probability of
an indefinitely continuing \emph{descendant lineage}, despite
almost-sure death of each finite compartment.  It does not
derive budding chemistry from the earlier reaction grammar.
The sampled budding template, raw daughter feedstock,
independent local environments, and a sufficiently large
completed-offspring mean are substantive extra premises.
If an installed cofactor can return to raw material, loss and reinstallation can change the route. The lower branching process treats environmental changes as parental death.  An infinite surviving path may therefore
contain no completed cofactor revision at all.  Thus it neither
proves that consuming the
reviser is necessary for persistence nor that the full
predeclared SRC renewal criterion holds across registered
challenges.  It also gives no nonvanishing lower bound as
\(n\to\infty\): \eqref{eq:v8-daughter-path-bound} may shrink
rapidly, while the mean failure hazard can grow with the number
of active components.  A shared environmental catastrophe may
kill all branches and invalidates the reduction to an ordinary Galton--Watson process.  Even without a terminal catastrophe, a common
generation-level environment can reverse the arithmetic-mean
inference: if each generation independently has a Poisson offspring mean of \(4\) or \(0.1\) with equal probability, the arithmetic mean is \(2.05>1\) but
\(\mathbb E\log m=\tfrac12\log(0.4)<0\), so the
classical random-environment branching criterion gives
almost-sure extinction
\citep{histBranch}.

For fixed finite \(n\), the condition \(M>1\) defines a nonempty open region of kinetic parameters.  For example,
\(\beta=g=10\delta\) and \(\sigma>1/2\) give
\(M>55/21>1\).  On a favourable sampled topology, sufficiently fast
assembly and uptake relative to degradation and environmental
flips make the daughter hitting probability exceed \(1/2\).
Independently sampled rates with full support on positive finite
values assign this strict region positive measure.  Provided the favourable topology has positive probability, the
unconditional chance over sampled laws and dynamics is then
positive after multiplication by the independent seed-budding
availability \(\ell_n>0\).  The argument uses full support to ensure positive mass on this region
and assumes unbounded supplies of separate local feedstock and fuel.
The Bernoulli topology result alone guarantees neither.
There is a quantitative distinction between making an individual reaction word likely and making the union of successful histories likely. Two enabled installations cannot both be first with probability tending to one. For a fixed favourable graph, take a directed activation tree and also an incoming edge to its root, available by strong connectivity. Multiply the rates of support gain, membrane restoration and initial activation by $L^2$. Give each installation option rate $L$. In both compatible regimes set the selected uptake rate and the selected budding rate equal to $L$, keeping all adverse rates fixed. We can then retain both selected clocks without thinning with $\beta=g=L$ and no excess from either clock. These are statements about a family of rate matrices and require the indicated independent controls.

Take success to mean full compatible charge. A fully supported but incompatible installation at zero charge will be called a waiting state. The intermediate steps have a bounded integer rank, given successively by missing support, missing installation and remaining charge, with an extra step for initial activation. On these approaches to full support, the total rate of gains that decrease the rank is at least a positive multiple of $L^2$. Events that fail to decrease it have total rate $O(L)$. Once support is complete, either installation advances the system from the raw state, and charging in a matched regime has rate of order $L$ against bounded competition. Each required decrease thus has probability at least $1-e$, with $e=O(1/L)$. A missing nonroot can be recovered from its parent when the other sites are present. The additional incoming edge supplies precisely the missing case at the root.

Let $m$ be the smallest success probability at a waiting state and $K$ a common rank bound. From rank $j$ the success probability is at least $m-je$ by induction, using $(1-e)c\ge c-e$ for $0\le c\le1$. In the compatible charging region the corresponding bound is $1-je$. At a waiting state a regime flip leads to that region with probability $p$ bounded below by a fixed $c>0$ since the accelerated events there are disabled. The other events remove one support mark or release the installation and allow another approach. Thus
\[
 m\ge p(1-Ke)+(1-p)(m-Ke),\qquad
 1-m\le Ke/c .
\]
This proves convergence to one from the precursor and both daughter starts. In the retained parent states the support and installation reactions are disabled. Only the desired budding or recharge is accelerated, so the discarded rate bound stays fixed. Hence $h_{\mathcal C},\sigma,a,b$ approach one, and \eqref{eq:v8-branching-survival} gives $y\to1$. At each strictly supercritical finite choice, the transient matrix inverse is continuous by its nonzero determinant. Choose the retained rates slightly below the available rates and the discard bound slightly above the resulting discard intensity, keeping the strict inequality \(M>1\). The finite minima and the strict inequalities persist in a relative neighbourhood. A parameter law with full support there assigns it positive probability.

The extra incoming edge has physical significance. In a directed cycle with only tree edges accelerated, after an incompatible installation at zero reserve the seed can be lost before the next regime flip. Suppress flips, cofactor release and the unaccelerated return to the seed over $n$ fixed unit intervals. In interval $i$ require loss of site $i$ if present. Independent proposal clocks give a positive lower bound independent of the rate of activation along the tree. By induction the sole parent of the next lost site is already absent, so it cannot return. While the installation is incompatible, neither harvesting nor a fuelled switch intervenes. With comparable positive installation rates this branch has nonvanishing probability. Thus the claim about aggregate reliability cannot in general be obtained by accelerating the tree alone.

Random autocatalytic sets formalise food-generated catalytic closure \citep{citeRaf}. Chemical ecology models account for growth and the effects of earlier seeding \citep{histEcology}, and \citet{histBranch} study branching in random environments. Protocell experiments demonstrate coupled growth and division of membrane compartments \citep{histCompartments}. In the present calculation, the same physical lineage accounts for daughter establishment, parental work depletion and recharge, material ancestry and any restoration of the reviser. The calculation does not establish a prediction unique to SRC when the physical states and transitions of a RAF, viability or chemical ecology model are fully matched.

Sections~\ref{sec:countable-birth}--\ref{sec:stochastic-network} treat formation and renewal in countable, continuous and spatial models, as well as branching lineages and stochastic reaction networks. We first examine how the cost of acquiring information constrains the actions available to a continuing lineage.

\section{When information changes the set of feasible actions}\label{core:information}
Section~\ref{d:block:4} connects an admissible change in a learning rule to the underlying resource dynamics. Here we ask which observations and physical records a controller needs to act on those dynamics. We retain the full cost of acquiring a record even when the subsequent change is refused.\label{ext:5406}

Two systems may differ in what their controllers can learn, or in the reserves available to act on a reading. To isolate either effect, first fix what is common to the descriptions.
\begin{prop}[Matching the physical law under shared
restrictions]\label{loc:core-physical-5056}
\label{prop:v8-conservative-embedding}
Let \(\mathfrak M\) be any class of fully specified laws of reaction and control with the same admissible boundary, challenge,
observation, intervention, cost, and lineage semantics.  Let
\(\mathcal A\subseteq\mathfrak M\) be any additional restriction on the physical laws, for instance a kinetic constraint. Every SRC realisation \(M\in\mathcal A\) has a full-state viability model \(V(M)\) with the same structural predicate, the same greatest fixed point in the finite-state case and the same transcript law under every common adaptive protocol. Thus a physical observation shared by these two descriptions cannot distinguish them.

\end{prop}
\begin{proof}\label{loc:core-physical-5065}
Take the identity embedding of every physical state and channel of
\(M\) into \(V(M)\).  On the common safe and eligible regions,
the positive-rate paid reachability relation is identical.  Thus
the repair and recurring-challenge clauses of Definition~\ref{def:v6-renewable-continuity} are identical.  In the finite-state case, the monotone operator \(\mathcal F\) of Proposition~\ref{prop:v6-life-fixed-point} and its greatest fixed point are
identical as well. Copy the initial law and all conditional choice, transition, observation and intervention kernels. Retain the hidden physical state and the protocol's random seed until projection. Integrating a common conditional kernel against equal history laws preserves equality, so induction gives equality of each prefix. Finite cylinders determine the measure on the coordinate $\sigma$-field. For a richer measurable path experiment, use the same path law in both models. A binary test based on event $A$ then has error sum $P(A)+P(A^c)=1$. Restricting to $\mathcal A$ preserves this construction for each member.

\end{proof}

This embedding concerns the physical test. The additional identification with living status is logically separate.

A quantitatively matched account of organisational closure, if supplied, inherits the same observation law. A qualitative closure diagram alone supplies no kinetic forecast.

In Proposition~\ref{learn:guards}, the distinction is whether an accessible participant enables restoration. A predictor can use that fact directly or infer it from another variable that determines which case holds. Extrapolation to new cases requires independent evidence for the guards, rates and reservoir conditions. A matched viability model given those observations inherits the same predictions.

\subsection{From mean viability forecasts to physical safety}\label{ext:6463}
\label{sec:v6-mean-to-pathwise}

A VCM forecast gives expected physical margins. AFM bounds persistent learning under its behavioural retention hypotheses \citep{adaptAFM}. The expected margin can stay positive even when individual trajectories cross a failure boundary. To bound that risk at successive decisions, we use conditional chance constraints related to stochastic barrier certificates \citep{santoyo2021}.

\begin{prop}[What a mean implies about collapse]\label{loc:core-physical-5088}
\label{prop:v6-mean-no-go}
Without a fixed upper cap, for every \(\mu>0\) and \(p\in(0,1)\) a nonnegative next-step
margin \(Y\) can have \(\mathbb E Y=\mu\) while
\(\Pr(Y\le0)=p\). If instead $Y$ is integrable and $Y\le B$ almost surely for $B>0$, then $\Pr(Y\le0)\le1-\mathbb EY/B$ and this bound is sharp for $0\le\mathbb E Y\le B$.

\end{prop}
\begin{proof}\label{loc:core-physical-5095}
Set \(Y=0\) with probability \(p\) and
\(Y=\mu/(1-p)\) otherwise.  It has the stated mean and failure
probability.  Replacing \(\mu\) with any larger positive value
increases the mean without reducing \(p\).
For the capped case use $Y\le B\mathbf1_{\{Y>0\}}$. The two-point law on $0,B$ attains equality. Even with a cap of one, replacing a constant $1/4$ by equal chances of zero and one increases the mean while raising the chance of collapse from zero to one half.
\end{proof}

Let \(\mathcal F_t\) be the history available to the material lineage at time \(t\), including the indication that it has survived to that time.
Let \(V_{i,t}>0\), \(i=1,\ldots,m\), be independently calibrated
safety margins, including available work above its minimum, the stock of each indispensable component and every reviser stock that is consumed and must remain active.  Failure occurs when any margin is nonpositive.  A
candidate action \(a\in A_t\) has an \(\mathcal F_t\)-measurable
debit \(C_{i,t}(a)\ge0\), including its own sensing, probe, memory,
shield, parameter-write, and restoration transactions.  If a debit
is random, it must instead be included in the random response below
or replaced by a certified pathwise upper bound. In the latter case, the first expression below gives a lower bound on the actual margin. Write
\[
 V_{i,t+1}=Y_{i,t+1}(a_t)-C_{i,t}(a_t),\qquad
 \mu_{i,t}(a)=\mathbb E[Y_{i,t+1}(a)\mid\mathcal F_t].
 \tag{\thesection-C2}\label{eq:v6-costed-next-margin}
\]
The random response \(Y\) includes fuel arrival, ordinary repair,
damage, and any uncertain restoration.  The predictor
\(\widehat\mu_{i,t}(a)\) is computed from on-board measurements.
Start in a safe state. If failure within a step is possible, include a monitor carrying the failure forward to the next observation. The uniform conditional bounds below must hold on a common survival event for all selectable interventions, with the correct law for the chosen action. This holds, for example, for simultaneously valid versions on a countable menu. Alternatively, certify the implemented selection directly.

\begin{thm}[From expected margins to pathwise safety after costs]\label{loc:core-physical-5123}
\label{thm:v6-mean-to-pathwise}
Take $m\ge1$, history-measurable nonnegative shock scales $\sigma_{i,t}$ and deterministic risk budgets $\alpha_t\in(0,1)$, $\beta_t\ge0$.  Suppose that, on each history still in
the safe set, a calibration event \(G_t\in\mathcal F_t\) satisfies
\(\Pr(G_t^c\cap\{\tau>t\})\le\beta_t\), and on \(G_t\)
\[
 |\widehat\mu_{i,t}(a)-\mu_{i,t}(a)|\le\epsilon_{i,t}
 \quad\text{for every enabled }a\in A_t\text{ and every }i.
 \tag{\thesection-C3}\label{eq:v6-uniform-calibration}
\]
Suppose also that the material shock has the conditional lower-tail
bound, uniformly over enabled actions,
\[
 \Pr\{Y_{i,t+1}(a)-\mu_{i,t}(a)\le-z
          \mid\mathcal F_t\}
 \le\exp[-z^2/(2\sigma_{i,t}^2)]\quad(z>0).
 \tag{\thesection-C4}\label{eq:v6-shock-tail}
\]
For \(\sigma_{i,t}=0\), interpret this as an almost-surely
nonnegative deviation.  Suppose the physically implemented,
history-measurable gate chooses an enabled action satisfying, for
every margin coordinate,
\[
 \widehat\mu_{i,t}(a_t)-C_{i,t}(a_t)-\epsilon_{i,t}
 > \sigma_{i,t}\sqrt{2\log(m/\alpha_t)}.
 \tag{\thesection-C5}\label{eq:v6-physical-risk-gate}
\]
Then the conditional probability of next-step material failure on
\(G_t\) is at most \(\alpha_t\), and for
\(\tau=\inf\{t\ge1:\min_iV_{i,t}\le0\}\),
\[
 \Pr(\tau\le T)\le\sum_{t=0}^{T-1}(\alpha_t+\beta_t).
 \tag{\thesection-C6}\label{eq:v6-pathwise-risk}
\]
If the certificates and gate are available for all times and the
sum of these budgets is below one, the same bound at
\(T\to\infty\) gives a positive lower bound on indefinite survival.
The theorem does not assert that a certified action always exists.
\end{thm}
\begin{proof}\label{loc:core-physical-5162}
On \(G_t\), uniform calibration applies to the selected action
despite adaptive selection.  The gate therefore gives
\(\mu_{i,t}(a_t)-C_{i,t}(a_t)>
 \sigma_{i,t}\sqrt{2\log(m/\alpha_t)}\).
If \(V_{i,t+1}\le0\), equation \eqref{eq:v6-costed-next-margin}
implies a negative shock at least this large.  The tail bound gives
probability at most \(\alpha_t/m\) for each coordinate.  A union
bound over \(i\) proves the one-step statement.  For first failure
at time \(t+1\), split according to \(G_t\). The safe, calibrated
part contributes at most \(\alpha_t\) and the complement at most
\(\beta_t\).  Sum the disjoint first-failure events through \(T\).
Monotone convergence gives the infinite-horizon statement.
\end{proof}
For an uncountable set of actions, a common event is essential. Take a uniform observation $X$ on $[0,1]$ and let $Y(a,X)=2$ except at $X=a$, where it is zero. For each fixed $a$, the constant two is a version of the conditional mean given $X$, and the downside deviation is zero almost surely. With zero debit, scale and calibration error, the numerical gate for those versions accepts $a=X$. This measurable choice fails with probability one.

If the shocks obey the stronger pathwise lower bound
\(Y_{i,t+1}-\mu_{i,t}\ge-B_{i,t}\) almost surely, replacing the
right side of \eqref{eq:v6-physical-risk-gate} by \(B_{i,t}\)
provides zero one-step exit risk on the calibration event.  A VCM mean at the end of the horizon \(\widehat V_{t+H}\) alone does not certify
intermediate safety. One needs a trajectory-level tail bound or
successive one-step gates.  A positive constant risk budget in
\eqref{eq:v6-pathwise-risk} yields no positive infinite-survival
guarantee.

An AFM update may be admitted through this gate.  If it also meets
the precise hypotheses of AFM's persistent-assimilation theorem,
that theorem's learning bound and \eqref{eq:v6-pathwise-risk}
then hold simultaneously.  Neither theorem implies that their
admissible-update sets intersect.  AFM's functional compatibility
\(\kappa\) is not a substitute for the componentwise margins in
\eqref{eq:v6-physical-risk-gate}. Proposition~\ref{learn:gap} already gives \(\kappa=1\) with opposed
viability directions.  When an AFM transaction changes the deployed
predictor or environment, its drift must enter
\(\epsilon_{i,t}\), as in Proposition~\ref{learn:lift}. When the two statements have separate failure allowances, subtract both in a joint probability guarantee unless their dependence supplies a tighter bound. Neither learning mechanism is required by the definition of a basal organisation.

\subsection{An information budget for viability-coupled learning}\label{ext:6601}
\label{sec:v8-information-budget}

A margin estimate can support a choice only if the physical law supplies enough information before the decision. For two laws requiring opposite repairs, we can quantify the information needed.

\begin{thm}[Information available from safe probes and its implications for viability]\label{loc:core-physical-5205}
\label{thm:v8-safe-information}
Let one material lineage face one of two physical laws
\(\theta\in\{0,1\}\), indistinguishable at the declared initial
state.  Before a fixed challenge deadline it may make adaptive,
same-lineage probes from a class guaranteed safe under both laws.
The two laws have the same probe guards and action availability.
Every such probe pays its actual sensing, work, integrity, and
parameter-write costs.  Suppose the physical budget and deadline
permit at most \(N\) initiated probes on any path. Given the actual history before each active probe, the conditional response law under law zero has relative entropy bounded by a constant $0\le\kappa<\infty$ relative to the corresponding distribution under law one, almost surely under law zero. Assign the full response record to successive probe stages, including timing, observations of pending probes, costs and guard failures. The conditional bound applies to each such joint record. All other prechallenge observations have identical conditional kernels under the two laws.

At the deadline the lineage must choose between two funded
material revisions \(a_0,a_1\), both available under both laws
with the same declared costs.  Revision \(a_\theta\) admits
a required viable continuation under law \(\theta\), while
\(a_{1-\theta}\) leaves the declared safe set with certainty.
There is no third continuing action or later rescue.  Let
\(q_\theta\) be the probability of failure under law \(\theta\)
for any physically implemented adaptive probe-and-revision policy.
Then
\[
 D_{\rm KL}(P_0\Vert P_1)\le N\kappa,
 \qquad
 q_0+q_1\ge1-\|P_0-P_1\|_{\rm TV}
 \ge\tfrac12 e^{-N\kappa},
 \tag{\thesection-I1}\label{eq:v8-safe-information}
\]
where \(P_\theta\) is the prechallenge transcript law.  In
particular, to guarantee \(q_0,q_1\le\alpha\) with \(0<\alpha<1/4\), it is
necessary that
\[
 N\kappa\ge\log\frac{1}{4\alpha}.
 \tag{\thesection-I2}\label{eq:v8-information-necessary}
\]
If \(\kappa=0\), the exact total-variation bound gives
\(q_0+q_1\ge1\), so at least one law has failure probability
at least \(1/2\), regardless of the computation used by the
learner.  If every safe probe consumes at least \(c>0\) units
of a margin with at most \(B\) net units available before the
deadline, one may take \(N\le\lfloor B/c\rfloor\).
\end{thm}
\begin{proof}\label{loc:core-physical-5246}
Include actions, stopping decisions and internal randomisation, including any seed used to choose the terminal revision, in the transcript. Pad after stopping with common null observations. The following entropy argument applies on measurable history spaces even when continuous readings give each individual history probability zero.

Let $D(P\Vert Q)\le d<\infty$ and write $r=dP/dQ$. For bounded measurable $f$, the pointwise inequality $rf+1-e^f\le r\log r+1-r$ yields
\[
  \mathbb E_P f+1-\mathbb E_Q e^f\le d,
  \qquad \mathbb E_P f-\log\mathbb E_Qe^f\le d .
\]
The second follows by shifting $f$ by $-\log\mathbb E_Qe^f$. Conversely, the first implies the entropy bound under absolute continuity. Indeed, clipping $\log r$ to $[-k,k]$, taking the lower endpoint at zero density, gives nonnegative integrands increasing to $r\log r+1-r$.

For next-record kernels $K_x,L_x$ with $D(K_x\Vert L_x)\le u(x)$ for $P$-almost every $x$, put $g(x)=\log\mathbb E_{L_x}e^f$ for any bounded test of the new record, which may contain the old history. This $g$ is bounded and measurable. Apply the second inequality to the kernels and the first to $g$ under the original laws. Addition gives
\[
 \mathbb E_{PK}f+1-\mathbb E_{QL}e^f\le d+\mathbb E_Pu .
\]
Here $PK\ll QL$ since zero mass under $QL$ forces zero conditional mass for $Q$-almost every history, hence for $P$-almost every history. The converse just proved applies. Common choices and common observations have $u=0$. Each probe slot costs at most $\kappa$ times its active indicator. Induction therefore gives
\[
 D(P_0\Vert P_1)\le\kappa\mathbb E_0 N_\pi\le N\kappa .
\]

The final choice \(a_0\) is a test of the two physical laws.  For
the event \(A=\{a_0\text{ is chosen}\}\), the terminal failure
probabilities obey \(q_0\ge P_0(A^c)\) and
\(q_1\ge P_1(A)\), so
\(q_0+q_1\ge1-\|P_0-P_1\|_{\rm TV}\). To derive the testing bound, take a test set of masses $p,q$ under the two laws, put $x=2(q+c)$ and $y=2(1-q+c)$ with $c>0$, and use $f=-\log x,-\log y$ on its two cells. Since $\mathbb E_1 e^f\le1$, concavity of the logarithm yields
\[
 -N\kappa\le p\log x+(1-p)\log y
    \le\log\bigl(px+(1-p)y\bigr).
\]
Consequently $e^{-N\kappa}/2\le pq+(1-p)(1-q)+c\le1-p+q+c$. Let $c\downarrow0$ and take the infimum over the sets to obtain the Bretagnolle--Huber bound in \eqref{eq:v8-safe-information}. Equation~\eqref{eq:v8-information-necessary} follows because bounding both failure probabilities by \(\alpha\) implies \(2\alpha\ge
\tfrac12e^{-N\kappa}\).  When \(\kappa=0\), the chain rule
instead gives identical transcript laws, and the exact
total-variation inequality yields the stronger sum bound.  A
pathwise resource debit of at least \(c\) per probe gives the
last assertion by the physical ledger.
\end{proof}

\begin{cor}[A measured binary sensor contrast]\label{loc:core-physical-5285}
\label{cor:v8-binary-sensor}
Under the physical and decision assumptions of
Theorem~\ref{thm:v8-safe-information}, suppose that, conditional
on the history and probe choice, a safe sensor returns a Bernoulli
bit with probabilities \(\tfrac12+\delta\) and \(\tfrac12-\delta\)
under the two laws, \(0<\delta<\tfrac12\). Given that history,
choice and bit, suppose the remaining response has the same
conditional law in both cases. This includes timing, pending status,
observed costs and guard failures. The information in the complete
response is then
\[
 \kappa(\delta)=2\delta\log\frac{1+2\delta}{1-2\delta}.
 \tag{\thesection-I3}\label{eq:v8-binary-information}
\]
Fix \(0<\alpha<1/4\). Suppose no permitted probe has larger conditional relative entropy
for its complete response. If the budget and deadline permit fewer
than \(\log(1/(4\alpha))/\kappa(\delta)\) probe initiations, no
policy can make both terminal failure probabilities at most
\(\alpha\). For \(\delta=0.1\) and \(\alpha=0.05\),
the necessary count is at least twenty probes.
\end{cor}
\begin{proof}\label{loc:core-physical-5301}
The KL divergence of
\(\mathrm{Ber}(\frac12+\delta)\) from
\(\mathrm{Ber}(\frac12-\delta)\) is
\(2\delta\log[(1+2\delta)/(1-2\delta)]\).
The common conditional kernel for the rest of the response
contributes zero further divergence. If the bit is itself censored
through a common observation kernel, data processing still gives
this upper bound. With the bound valid for every allowed probe,
apply \eqref{eq:v8-information-necessary}. At the stated values,
\(\log 5/\{0.2\log(1.5)\}\approx19.85\), so the integer lower
bound is twenty. The bit probabilities alone would leave open
the possibility of extra information in the response time.
\end{proof}

\begin{cor}[Exact paid decision threshold in a clocked sensor class]\label{loc:core-physical-5312}
\label{cor:v8-exact-sensor-window}
Suppose the binary sensor above returns one conditionally independent
bit per fixed-duration safe operation, no other observation carries
information about \(\theta\), and exactly \(N\) completed paid
operations are feasible on every prechallenge path within the
deadline and work ledger, with no more than \(N\) allowed.  Suppose
the counter, comparison, tie randomisation and deadline control are funded, and that the correct terminal revision succeeds with certainty
through the declared test horizon.  Put \(p=\frac12+\delta\).
The smallest achievable
worst-case terminal failure probability over all policies is
\[
 R_N(\delta)=
 \sum_{k=0}^{\lfloor(N-1)/2\rfloor}
 \binom{N}{k}p^k(1-p)^{N-k}
 +\mathbf1_{\{2\mid N\}}\frac12
 \binom{N}{\lfloor N/2\rfloor}p^{N/2}(1-p)^{N/2}.
 \tag{\thesection-I4}\label{eq:v8-exact-risk}
\]
Thus in this class a learner using safe funded operations achieves a failure probability of at most \(\alpha\) under both laws if and only if
\(R_N(\delta)\le\alpha\).  For \(\delta=0.1\) and
\(\alpha=0.05\), the smallest feasible operation count is 67.
\end{cor}
\begin{proof}\label{loc:core-physical-5336}
For \(S\), the number of positive signals, the likelihood ratio
of law zero to law one is
\([(\frac12+\delta)/(\frac12-\delta)]^{2S-N}\).
It exceeds one exactly when \(S>N/2\).  Choose \(a_0\) in that
case, \(a_1\) when \(S<N/2\), and randomise equally at a tie.
The two error probabilities are equal by signal symmetry and
equal the displayed binomial tail.  This likelihood-ratio rule
minimises average error under equal prior odds. Because it
equalises the two errors, it also minimises their maximum.
For the lower bound, presample all $N$ bits, ignoring the unused suffix when simulating an adaptive rule. Any common randomisation is then a randomised decision on these words. For a word of masses $w,w'$, the contribution to the sum of errors is $wz+w'(1-z)$ at rejection probability $z$, minimised by the likelihood comparison. At a tie with $N>0$, using the first bit instead of a fair coin also halves the tie mass by complementation. At $N=0$, take the lower tail to be empty. Independent randomisation is then needed to attain a worst-case error of $1/2$.

At $p=3/5$ form
\[
 U_n=\sum_{k=0}^n\binom nk3^k2^{n-k}
 \bigl(2\mathbf1_{\{2k<n\}}+\mathbf1_{\{2k=n\}}\bigr).
\]
Then $R_n=U_n/(2\cdot5^n)$. Integer summation gives $10U_{66}>5^{66}$ and $10U_{67}<5^{67}$. One may generate successive weights in each sum from $2^n$ by multiplying by $3(n-k)/(2(k+1))$. Since an unused bit can be ignored, the optimal error is nonincreasing, proving minimality.

\end{proof}

\paragraph{A reaction network with explicit costs.}
The assumptions of the general information bound can be realised in a bounded
compartment with a
baseline route, one active reviser packet, and an on-board work store
partitioned into a protected terminal-revision reserve and a
spendable probe margin \(B\).  Before the deadline no replenishing
fuel arrives.  Each probe consumes \(c\) work units and triggers
exactly one of two competing sensor-output reactions with a common
total rate \(\lambda\). Their rate ratios produce the Bernoulli
probabilities \(\frac12\pm\delta\) under the two unobserved
physical laws, while waiting time supplies no further information.
The signal products are read and then
exported as waste.  At the deadline the system's internal gate
spends the protected reserve and its one reviser packet to install
route \(c_0\) or \(c_1\).  Only \(c_\theta\) admits the arriving
fuel packet needed to meet an unavoidable maintenance debit. The
other route has no uptake and exits the safe set.  All probes and both installations incur explicit work and material costs, and the
lineage boundary stays fixed. The two cause-specific densities are the common density $\lambda e^{-\lambda t}$ times the respective bit probabilities. Censoring a wait at the deadline is a common operation and cannot increase information. Charge each probe when it starts, even if it is still pending at the deadline, and exclude late reactions from the terminal choice. There is positive probability of no arrival by any finite deadline. This mechanism realises the information bound with a single consumed reviser. Guaranteed completion in a specified time and renewal of that reviser would require further mechanisms.

The relative-entropy chain rule and the testing inequality are
standard results in information theory. The testing bound follows from the total variation estimate of \citet{histTesting}. Safe exploration with a known initial
safe region or restricted action set has been studied by \citet{adaptSafe} and \citet{histLinearSafe}. The
physical implication is that a high-reliability choice between opposed mandatory repairs requires enough safe, affordable information before the challenge. Additional viable actions may remove this binary constraint. The budget inequality alone does not ensure that an informative probe or a feasible learner exists.

\subsection{How local regulatory changes can produce a model}\label{ext:6797}
\label{sec:local-model-transition}

Formation can be analysed directly from the graph of paid local regulatory changes. We first ask whether a material path can end in a powered, causally used register. Its probability and time to operation depend on the rates along the path and the risks of competing events. Selection among the resulting states is a separate question.

Fix a finite challenge horizon \(T\) and a finite physical regulatory
state space \(\mathcal G\). A state \(g\in\mathcal G\) specifies actual
sensor couplings, memory material, transition gates, damage, and fuel and
work stocks of one continuing lineage. The initial state \(g_0\) belongs to a materially maintained organisation without a model. Every allowed edge \(g\to g'\) is a local
reaction with a positive rate and a work-and-material transaction on the
same ledger as the lineage's ordinary maintenance. An edge that destroys
the lineage goes to an absorbing failure state \(F\). A nonselective
turnover reaction may return a regulatory variant to the same viable
model-free state \(g_0\). The reaction does not test the proximity of the variant to a desired model.

Let \(\mathsf{UM}_\varepsilon(g)\) mean that \(g\) carries an energised,
intervention-certified apparatus capable of executing the physical
self-model operations of Definition~\ref{def:physical-self-model} and that the joint laws it generates for its own possible continuations have total-variation error at most
\(\varepsilon\) over the stated action and horizon domain. The
definition requires a powered register, online updating from the
lineage's own sensors, coherent readout for unchosen actions, a
material self-connector, and selective causal interventions on the
counterfactual readout that can change physical revision. A direct
\(z\mapsto c\) reflex or a policy-only lookup fails it. A circuit that
actually stores, updates, and uses the joint counterfactual laws may
qualify even if its logic is implemented by tables. This is a
physical causal test, not a post-hoc interpretation of action traces.

Write \(\mathcal M_\varepsilon=\{g:\mathsf{UM}_\varepsilon(g)\}\). Membership in this set is determined from the completed material reaction network
and interventions. The innovation reactions do not use
\(\mathcal M_\varepsilon\) as a target. Let \(P\) be the finite set of
safe, model-free regulatory states visited during one innovation trial.
The trial stops on first entry into \(\mathcal M_\varepsilon\), physical
failure \(F\), or a safe, nonselective reset \(R\). Suppose every such
trial is transient, so its restricted continuous-time generator \(Q\)
on \(P\) has all eigenvalues with negative real part. Let
\(b_{\mathcal M},b_F,b_R\) be the vectors of exit rates from \(P\) into
these three destinations. Conservation of total exit rates gives
\(-Q\mathbf1=b_{\mathcal M}+b_F+b_R\).
Count a marked reset as an exit even if its material destination equals its starting state. Include reset latency and funding in the trial. The finite challenge horizon $T$ specifies the domain of the model test. The innovation experiment runs until an actual trial exit.

\begin{thm}[Conditions, probability and timing of endogenous model formation]\label{loc:core-physical-5428}
\label{thm:local-model-origin}
For an initial model-free regulatory state \(g_0\in P\), define
\begin{align*}
 p&=\bigl[(-Q)^{-1}b_{\mathcal M}\bigr]_{g_0},
 &f&=\bigl[(-Q)^{-1}b_F\bigr]_{g_0},\\
 r&=\bigl[(-Q)^{-1}b_R\bigr]_{g_0},
 &t&=\bigl[(-Q)^{-1}\mathbf1\bigr]_{g_0}.
\end{align*}
Then \(p+f+r=1\), \(t\) is the mean duration of one trial, and
\(p>0\) if and only if a positive-rate, paid, safe path from \(g_0\)
reaches \(\mathcal M_\varepsilon\) before \(F\) or \(R\). If a safe reset
starts an independent trial with the same laws, the probability of
forming a model before failure is
\begin{equation}
 \Pr_{g_0}(T_{\mathcal M}<T_F)=\frac{p}{p+f}
 \quad(p+f>0),
 \label{eq:local-model-probability}
\end{equation}
and the mean time to one of these two terminal outcomes is
\begin{equation}
 \mathbb E_{g_0}[T_{\mathcal M}\wedge T_F]
       =\frac{t}{p+f}.
 \label{eq:local-model-time}
\end{equation}
In particular, when \(p>0\) and \(f=0\), a funded,
intervention-certified apparatus activates almost surely in that
continuing lineage after mean time \(t/p\). Establishing that the model operates over an interval requires the additional evidence of Theorem~\ref{thm:full-chain}.
When \(p=0\), neither repeating those same trials nor selecting among their outcomes can create the model under the fixed reaction law and fuel feed. Changing the feed
may enable an existing fuel-dependent channel and therefore changes the
generator. To rule out formation independently of the fuel supply, every admissible feed state must lack a route to model formation.
\end{thm}
\begin{proof}\label{loc:core-physical-5464}
Uniformise with rate $a>0$ above all total exit rates. At a tick the unresolved transition matrix is $H=I+Q/a$, with exit column $b/a$ for each of the three marks. At a state of actual rate $\lambda$ the probability of avoiding an actual event up to $t$ is
$\sum_n e^{-at}(at)^n(1-\lambda/a)^n/n!=e^{-\lambda t}$, and the relative cause probabilities are unchanged. Thus the probability column of the selected exit through tick $n$ is
\[
 u_n=\sum_{j<n}H^j b/a.
\]
It increases to a vector $u\le\mathbf1$ satisfying $u=b/a+Hu$. By transience $-Q$ is invertible, giving $u=(-Q)^{-1}b$. Summing the three columns gives one. Each term in the sum is nonnegative, so a positive value is equivalent to a finite path of positive factors ending in the given mark. Removing dummy ticks leaves the claimed paid path.

In particular $H^n\mathbf1\to0$. For a coordinate column $e_i$,
\[
 a^{-1}\sum_{j<n}H^j e_i=(-Q)^{-1}(e_i-H^n e_i)
   \longrightarrow(-Q)^{-1}e_i .
\]
This is also the integral of $e^{Qt}e_i$ on $[0,\infty)$ by nonnegative summation of the uniformisation series, since each Poisson weight has integral $1/a$. Summing the coordinates integrates the unresolved probability and gives the mean trial duration.

With a fully funded reset, the probability of starting trial $j+1$ is $r^j$. Sum $r^j p$ and $r^jt$ over $j\ge0$ to obtain \eqref{eq:local-model-probability} and \eqref{eq:local-model-time} for $p+f>0$. Duration and outcome within a trial need not be independent. If $p=f=0$ there is no terminal outcome and the mean resolution time is infinite. For $p=0$ the path test excludes formation under the specified law. For $f=0<p$ the success probability is one.

\end{proof}

A newly formed apparatus still faces damage, upkeep and the cost of renewing its means of revision. Applying the return test to the augmented state can yield zero probability of indefinite operation even after a genuine episode in finite time.

\begin{thm}[Selection after accounting for the cost of a physical model]\label{loc:core-physical-5485}
\label{thm:paid-model-selection}
Let \(\mathcal Q\) be a finite family of material comparison challenges
drawn independently with probabilities \(\pi(q)>0\). A newly formed
\(\mathsf{UM}_\varepsilon\) lineage \(M\) and a model-free resident
\(R\), including any direct-sensor reflex, have per-challenge survival
probabilities \(s_M(q)\) and \(s_R(q)\) after \emph{all} model-writing,
revision, and repair work has been paid. Conditional on surviving a
challenge, each phenotype returns to its complete material renewal state.
Given any surviving history, the next challenge has law \(\pi\) and the
conditional survival probabilities are again the stated ones. Define
\[
 \bar s_M=\sum_{q\in\mathcal Q}\pi(q)s_M(q),\qquad
 \bar s_R=\sum_{q\in\mathcal Q}\pi(q)s_R(q).
\]
If \(0<\bar s_R<\bar s_M\leq1\), and the physically formed
population of \emph{extant} lineages at the start of the challenge
sequence has probability \(w>0\) of type \(M\), with all others of type \(R\), sample one individual at that initial time and condition on its survival through $N$ challenges. Assuming the two types persist, the conditional probability of type \(M\) is
\begin{equation}
 W_N=\frac{w\bar s_M^N}
          {w\bar s_M^N+(1-w)\bar s_R^N}
       \longrightarrow1.
 \label{eq:paid-model-selection}
\end{equation}
The formation process of Theorem~\ref{thm:local-model-origin} supplies
such a positive \(w\) when the selected live model has positive mass without placing \(M\) in the initial state. For example,
after one innovation trial, conditioning on a live model or live
resident reset gives \(w=p/(p+r)\) when \(p+r>0\), with \(w>0\) precisely for \(p>0\). Physical failure
outcomes are excluded before the challenge sequence begins.
The strict inequality can be checked without assuming that models are
intrinsically fitter. Suppose \(M\) chooses the higher-survival branch
on each \(q\) and \(R\) agrees except on a set \(D\). Before
charging \(M\)'s extra model work, \(R\)'s wrong choice on each \(q\in D\)
reduces its survival probability by \(\delta_q>0\) relative
to that of \(M\). When the two types agree, they have the same survival probability before the extra model debit. If the \emph{net} reduction of \(M\)'s mean
survival due to its additional funding cost, relative to \(R\)'s
cost, is at most \(\kappa\), then a sufficient condition for a strict survival advantage is
\begin{equation}
 \sum_{q\in D}\pi(q)\delta_q>\kappa.
 \label{eq:paid-model-advantage}
\end{equation}
More generally, any pre-debit survival difference off $D$ enters the left side with its sign and challenge weight, taking model survival minus resident survival.
If \(M\) physically compares its generated branch probabilities and
selects the branch with the larger estimate, and each estimate has error
at most \(\varepsilon\), it chooses the higher-survival branch on every
comparison whose true margin exceeds \(2\varepsilon\). Thus a finite
uniform accuracy bound supplies this premise on a challenge family
with that margin.
Here $\kappa\ge0$ is in units of survival probability. With equal survival before the extra debit on agreeing challenges, an equally informed reflex that agrees on every challenge leaves the advantage sum zero. Comparing raw work costs requires the physical map from expenditures to survival.

\end{thm}
\begin{proof}\label{loc:core-physical-5535}
For a randomly sampled extant initial lineage, the probability of carrying a model and surviving all \(N\) independent challenges is
\(w\bar s_M^N\). The corresponding resident probability is
\((1-w)\bar s_R^N\). Conditioning on survival gives
\eqref{eq:paid-model-selection}, whose limit follows from
\(\bar s_R/\bar s_M<1\). Before additional model funding, agreement
outside \(D\) gives equal survival and each wrong resident choice on
\(q\in D\) yields advantage \(\delta_q\). The mean gross advantage
is therefore the left side of \eqref{eq:paid-model-advantage}. Subtract
at most \(\kappa\) to obtain the strict net inequality.
Total-variation error bounds the error of every event probability by
\(\varepsilon\). The difference of two estimated branch values can
therefore err by at most \(2\varepsilon\), proving the margin claim.
Under that equality and complete agreement, $D=\varnothing$ and the sufficient strict inequality fails. The sampling convention matters. With one certain model survivor and one resident surviving with probability $1/2$, uniform sampling among the realised survivors gives model probability $3/4$. Conditioning an initially uniform draw on its survival gives $2/3$.

\end{proof}

The limits of distinguishing a model from a policy table by finite observations follow from Proposition~\ref{prop:no-behavioral-model-certificate}. The comparison below therefore measures physical resource and transfer costs.

\begin{thm}[A cost comparison for a shared generator and a flat table]\label{loc:core-physical-5555}
\label{thm:compositional-model-window}
For each \(d\geq1\), consider \(d\) buffered, independently repairable
material modules in one lineage. Their sensed own-state vector is
\(\theta\in\{0,1\}^d\). A counterfactual route word
\(a\in\{0,1\}^d\) produces one-epoch joint outcome
\(Y=(Y_1,\ldots,Y_d)\). The coordinates are conditionally independent at each sensed state and imposed route, with
\[
 \Pr(Y_i=1\mid\theta,\operatorname{do}(a))
 =\begin{cases}2/3,&a_i=\theta_i,\\1/3,&a_i\ne\theta_i.\end{cases}
\]
The buffer keeps the lineage viable until the end of the query epoch.
Allow a sufficiently large constant times $d^2$ bit operations per epoch. Require bounded total charges per elementary operation and per stored bit held through the epoch, uniformly in $d$. Include sensing, addressing, comparison, gate control and terminal readout, with the lineage supplying the required working memory and energy.

Route changes and module repair have the same separately paid
transactions for both compared implementations, so \(B_d\) is the
budget available for storing and answering continuation queries.
For every subset \(J\subseteq\{1,\ldots,d\}\), the query can ask for
the probability of the joint event \(B_J=\{Y_i=1\ \forall i\in J\}\)
under \(\operatorname{do}(a)\), and compare it with a specified
rational benchmark drawn from the finite midpoints between distinct
attainable event probabilities. Each such benchmark has an
\(O(d)\)-bit exact encoding.

The lineage's own sensors supply the inputs to a single action-conditioned product generator
\(G_\theta(a)=\bigotimes_i{\rm Bernoulli}(p_i(\theta_i,a_i))\).
It represents every such joint law using \(d\) sensed bits and a shared local rule. Its physical connector reads the same lineage's $\theta$ after each epoch and rewrites that register at the stated cost. Connect the comparison to two distinct paid actions. For $J=\{i\}$ and benchmark $1/2$, clamping one predictive factor from $1/3$ to $2/3$ reverses the action while the immediate plant state remains fixed. This is the required causal use. For general $J$ the circuit calculates
the exact probability
\begin{equation}
 G_\theta^a(B_J)=\frac{2^{k(\theta,a,J)}}{3^{|J|}},\qquad
 k(\theta,a,J)=|\{i\in J:a_i=\theta_i\}|,
 \label{eq:compositional-law}
\end{equation}
using \(O(d)\) stored own-state bits and \(O(d^2)\) elementary
bit operations per query within that epoch. By contrast, a
\emph{flat, nonsharing}
lookup specified to retain a separate probability row for every
triple \((\theta,a,J)\) needs \(2^{3d}\) rows. If each retained row incurs a maintenance cost with a common positive lower bound \(u\), for all sufficiently large $d$ the following interval of budgets funds the shared generator and excludes the prescribed flat table.

\begin{equation}
 C\,d^2\leq B_d<u\,2^{3d}
 \label{eq:compositional-budget}
\end{equation}
Here $C>0$ is independent of $d$. The controller must answer every comparison in the family. Full support alone would give no uniform expected loss against a partial table. A compact direct algorithm using the same factorisation can also fit this budget.

\end{thm}
\begin{proof}\label{loc:core-physical-5604}
Conditional independence gives the product law and
\eqref{eq:compositional-law}. Count the matching indices in \(J\)
with one pass over the \(d\) sensor and action bits, maintaining
integer counters $k$ and $|J|$ of $O(\log(d+1))$ bits. Over denominator $3^d$ the numerator is $A=2^k3^{d-|J|}$. Initialise the single bit at position $k$ and repeat $x\mapsto x+2x$ exactly $d-|J|$ times. The second operand is a wire shift. One carry bit and one addition per position suffice, and $2d+2$ positions accommodate even the sum of two numerators. Compare $2A$ with the sum of the reference numerators at a midpoint. Thus all counters, registers and shared working memory fit in $O(d)$ bits and the scan, multiplications and final comparison use $O(d^2)$ elementary operations. A nonzero probability difference is at least $1/(2\cdot3^d)$ in this comparison. Ties can occur, for example $(2/9+4/9)/2=1/3$. Use exact arithmetic or allow either action there.

The stipulated costs give debit at most $Cd^2$. If holding a bit is charged at each elementary time step, a sequential implementation can instead incur cubic cost. Its actual debit must then replace this quadratic bound.

There are \(2^d\) possibilities
for each of \(\theta,a,J\). Independent storage for every triple
has exactly \(2^{3d}\) rows and costs at least \(u2^{3d}\).
The polynomial and exponential bounds leave a nonempty interval
for \(B_d\) for all sufficiently large \(d\). The pointwise requirement means that the controller must handle every queried comparison. The resource separation holds for these two implementations. Other circuits need not use a flat table.
\end{proof}

The innovation law need never evaluate a model predicate. We apply the intervention test to the states it produces. The resulting formation times, resource windows and selective advantages depend on the particular channels and comparisons available.

\subsection{Model onset under hybrid material variation}\label{ext:7091}
\label{sec:hybrid-model-onset}

The finite regulatory graph decides whether a paid route to a self-model
exists. A physical lineage can also have continuously varying conformations,
spatial coordinates, and transport dynamics between its chemical jumps.
The following result treats those coordinates without installing a target
circuit or a model in the initial state. Its conditions concern the
\emph{actual} generator of a model-free material lineage. Continued
viability alone cannot create an unavailable sensor, memory, or readout
channel.

Let \(X_t\) be a nonexplosive, right-continuous strong Markov process on a
standard Borel material state space with a specified Polish topology. Its coordinates include the lineage's
work store, repair and revision components, environmental regime, physical
regulatory configuration, and the reaction transactions in the work ledger
\eqref{eq:physical-work-ledger}. Its jumps and continuous transport are
intrinsic paid dynamics. Let \(C\) be a set of materially viable states
with no active self-model according to Definition~\ref{def:physical-self-model}. Let \(D\) be irreversible failure of that
same material lineage. Let \(K\) be a post-activation set on which every
state passes the physical self-model intervention test and all model
updating, repair, and revision work is paid. Before hitting \(K\cup D\),
the process stays in \(C\). Put \(T_A=\inf\{t\ge0:X_t\in A\}\). The
post-activation process may have a different generator because physically
connecting and powering a register changes its reaction channels.
Use measurable, disjoint terminal sets and a completed right-continuous filtration. Assume the first terminal times and regeneration times used below are stopping times, with the required states attained whenever finite. For an open set, the infimum of entry times need not be attained. For example, $X_t=t$ enters $(0,1)$ at arbitrarily small positive times but is zero at the infimum.

For \(A\subseteq C\), define the killed pre-activation kernel
\[
 P_t^{0}(x,A)=\Pr_x\{T_{K\cup D}>t,\ X_t\in A\}.
\]
A local configuration set \(B\subseteq C\) enables an internal
activation reaction only when its required material contacts and fuel
are present. This is a reaction guard in the generator. A smaller set
\(B'\subseteq B\) allows time for the reaction to occur before
continuous motion or another jump breaks the contacts.

\begin{thm}[Funded model onset in a hybrid material process]\label{loc:core-physical-5662}
\label{thm:hybrid-model-onset}
Suppose there are \(\Delta,\delta>0\), a probability measure \(\nu\)
on \(C\), and \(\eta,q,a_0>0\) satisfying the following conditions.
\begin{enumerate}
\item For every \(x\in C\), the actual killed kernel satisfies
\(P_\Delta^0(x,A)\ge\eta\nu(A)\) for every measurable
\(A\subseteq C\), and \(\nu(B')>0\).
\item Starting from any \(y\in B'\), the dynamics with only the
activation clock suppressed remain in \(B\), materially viable, for
at least \(\delta\) with probability at least \(q\). While in \(B\),
the internal successful-activation hazard into \(K\) is at least
\(a_0\). It is coupled to the suppressed dynamics by the usual
state-dependent exponential clock.
\item After activation, \(K\) is support closed under the actual
post-activation dynamics, including environmental changes, damage,
work debits, repair, and model updates. Every state of \(K\) retains
the same material lineage and the energised, intervention-certified model apparatus.
\end{enumerate}
Set \(L=\Delta+\delta\) and
\[
 p=\eta\nu(B')q(1-e^{-a_0\delta})>0,\quad
 d=\sup_{x\in C}\Pr_x\{T_D<T_K,\ T_D\le L\},\quad
 d_*=\min\{d,1-p\}.
\]
For every initial model-free state \(x\in C\) and integer \(n\ge1\),
\begin{align}
 \Pr_x\{T_K\le nL,\ T_K<T_D\}
 &\ge \frac{p}{p+d_*}
       \bigl[1-(1-p-d_*)^n\bigr],
       \label{eq:hybrid-onset-finite-time}\\
 \Pr_x\{T_K<T_D\}&\ge \frac{p}{p+d_*},
 &\mathbb E_x[T_{K\cup D}]&\le \frac{L}{p},
       \label{eq:hybrid-onset-prob-time}\\
 \mathbb E_x[T_K\mid T_K<T_D]
 &\le \frac{L(p+d_*)}{p^2}.
       \label{eq:hybrid-onset-conditional-time}
\end{align}
If \(d=0\), a funded, model-capable apparatus activates almost
surely in finite mean time at most \(L/p\). If \(d>0\), the bounds quantify the probability and timing of activation before material death. Once \(K\) is reached it persists
through the environmental changes represented in its actual support.
Mixing, local activation and funded persistence are separate hypotheses.

\end{thm}
\begin{proof}\label{loc:core-physical-5707}
Starting from \(x\in C\), the first condition gives probability at
least \(\eta\nu(B')\) of remaining viable without an active model in \(B'\) at time
\(\Delta\). By the strong Markov property, couple the ensuing path to
one with activation suppressed. With probability at least \(q\) that
path stays in \(B\) and alive for \(\delta\). On this event the
integrated activation hazard is at least $a_0\delta$. Run it against an independent unit exponential threshold and identify the physical trajectory with the suppressed path until that threshold is reached. The conditional probability of activation is at least $1-e^{-a_0\delta}$. Thus the probability of hitting \(K\)
before \(D\) during any length-\(L\) trial is at least \(p\),
uniformly over its starting state in \(C\). Its probability of death
before model onset during that trial is at most \(d_*\), since it is at
most the stated \(d\), and success probability at least \(p\)
leaves at most \(1-p\) for the disjoint death event.

After any trial that reaches neither \(K\) nor \(D\), the state remains
in \(C\), so the same conditional bounds apply at the next trial by
strong Markov conditioning. Let \(F_n\) be the infimum over \(C\) of
the probability of successful activation within \(n\) trials. For
\(0\le F_{n-1}\le1\), minimising
\(s+(1-s-f)F_{n-1}\) over \(s\ge p\), \(f\le d_*\), and
\(s+f\le1\) gives
\(F_n\ge p+(1-p-d_*)F_{n-1}\). With \(F_0=0\), iteration proves
\eqref{eq:hybrid-onset-finite-time}, and its limit proves the first
part of \eqref{eq:hybrid-onset-prob-time}. The probability of no
terminal event for \(n\) complete trials is at most \((1-p)^n\).
Integrating this geometric tail in blocks of length \(L\) gives the
mean-time bound. Finally,
\(\mathbb E[T_K\mathbf1_{\{T_K<T_D\}}]\le
\mathbb E[T_{K\cup D}]\). Divide by the success-probability lower
bound to obtain \eqref{eq:hybrid-onset-conditional-time}. Support closure of \(K\) preserves the paid apparatus after entry.
An actual ongoing episode needs a positive operational witness.
\end{proof}

\begin{cor}[Finite-lifetime ongoing model episodes]\label{loc:core-physical-5740}
\label{cor:hybrid-model-episode}
Replace the support-closed \(K\) by the set \(M\) of physically active
funded self-model states, retain the first two hypotheses of Theorem~\ref{thm:hybrid-model-onset} for the process killed at \(M\cup D\), and
form \(p,d_*\) with \(M\) in place of \(K\). Suppose every activation
state reached in \(M\) has conditional probability at least
\(r_h>0\) of keeping the model operational and fully funded for the next
\(h>0\) time units, through at least one environmental change,
while completing a cycle in which it updates from its own sensors, produces a joint readout and uses that readout to control an action. Then
\[
 \Pr_x\{\text{a funded model episode of duration }h
          \text{ begins by }nL\}
 \ge r_h \frac{p}{p+d_*}
       \bigl[1-(1-p-d_*)^n\bigr].
\]
Thus a fatal shock channel can rule out indefinite persistence almost surely while leaving positive probabilities of model formation and operation for a nonzero interval.
\end{cor}
\begin{proof}\label{loc:core-physical-5761}
The formation part of Theorem~\ref{thm:hybrid-model-onset} uses only
the pre-activation kernel and local hazard. Apply
\eqref{eq:hybrid-onset-finite-time} to the first hit of \(M\) before
failure, then apply the strong Markov property at \(T_M\) and the
uniform conditional episode probability \(r_h\).
The start deadline $nL$ therefore permits completion of the witnessed episode by $nL+h$.
\end{proof}

\begin{cor}[Regenerative onset without global minorisation]\label{loc:core-physical-5770}
\label{cor:hybrid-model-regeneration}
The uniform kernel bound of Theorem~\ref{thm:hybrid-model-onset} may be
replaced by a local return structure. Let \(\mathcal A\subset C\) be a
physical regeneration basin. From an initial \(x_0\in C\), suppose
\(\Pr_{x_0}(T_{\mathcal A}<T_{K\cup D})\ge a>0\), and the mean time to
\(\mathcal A\cup K\cup D\) is at most \(M_0\). At each successive visit
to \(\mathcal A\), let an intrinsic, nonzero-duration excursion end
at the next physically defined regeneration return to \(\mathcal A\)
or the first hit of \(K\cup D\). Conditional on every prior history,
suppose the excursion hits \(K\) with probability at least \(b>0\),
hits \(D\) with probability bounded above by a number \(0\le d_{\mathcal A}\le1\), and has mean
duration at most \(M_1<\infty\). Then
\[
 \Pr_{x_0}(T_K<T_D)\ge
    a\frac{b}{b+d_{\mathcal A}},\qquad
 \mathbb E_{x_0}[T_{K\cup D}]
    \le M_0+\frac{M_1}{b}.
\]
A local killed-kernel and activation estimate restricted to excursions
from \(\mathcal A\) may certify \(b\). It need not hold uniformly
over all surviving states. A nonnegative Lyapunov function
\(W\) satisfying \((\mathcal LW)(x)\le-c<0\) before the first hit of
\(\mathcal A\cup K\cup D\), with integrable stopped Dynkin identity,
allows one to take \(M_0=W(x_0)/c\). Neither Lyapunov drift nor recurrence
alone ensures \(b>0\). A physical model-forming route is still
required.
\end{cor}
\begin{proof}\label{loc:core-physical-5798}
After entry into \(\mathcal A\), the conditional probability of
another excursion without terminal formation or death is at most
\(1-b\). The expected number of excursions is therefore at most
\(1/b\), and the mean additional time is at most \(M_1/b\).
Summing the lower bound on success and the upper bound on death over
excursion starts gives \(P_D\le(d_{\mathcal A}/b)P_K\) and
\(P_K+P_D=1\). Hence the success probability from the basin is at
least \(b/(b+d_{\mathcal A})\). Multiply by the probability of
reaching the basin before either terminal set. The initial approach
time and the subsequent excursion time give the mean bound by the
tower property. Finally, stopping Dynkin's identity at
\(t\wedge T_{\mathcal A\cup K\cup D}\) yields
\(c\,\mathbb E[t\wedge T_{\mathcal A\cup K\cup D}]\le W(x_0)\).
Monotone convergence gives the displayed Lyapunov certificate.
\end{proof}

A jointly continuous strictly positive transition density of the killed kernel on a compact viable region gives a uniform lower bound there. The guarded neighbourhood $B'$ must also have positive measure.

\paragraph{A continuous-state material example.}
Let \(I_t\in\{0,\ldots,m\}\) count completed local bonds among an
unpowered sensor, memory, readout, and material gate. Adjacent paid
attachment and turnover reactions have rates
\(i\to i+1:\lambda_i>0\) and \(i\to i-1:\mu_i>0\) when the
corresponding neighbour exists. Let an independent material orientation
\(\theta_t\in\mathbb T\) follow
\(d\theta_t=\sqrt{2D_\theta}\,dW_t\pmod {2\pi}\), with
\(D_\theta>0\). The material lineage funds these local changes and
continues its ordinary repair in every pre-activation state. Initially
\(I_0=0\), and the connector and model register are inactive. An
internal activation reaction runs at rate \(a_0>0\) whenever
\(I_t=m\) and \(\theta_t\in J\), and at zero rate otherwise. Here \(J\) is a nonempty open arc and
the reaction physically powers and connects the completed apparatus. The
apparatus is stipulated to pass every intervention clause of Definition~\ref{def:physical-self-model} once connected and to enter a verified
funded support-closed core \(K\). The latter condition can, for
example, be checked by the resource inequalities of Theorem~\ref{thm:renewable} in a deterministic regular-class host. There is
no active model in the initial state and no universal circuit grammar
in this example. The specific allowed bonds and activation guard are
still physical assumptions.

For any $\Delta>0$ the finite bond chain has $P_I^\Delta(i,j)>0$ for every pair. In the uniformisation series, a path of adjacent steps contributes a positive term, including the empty path for $i=j$. Take the minimum over the finite pairs. For the orientation use $P=2\pi$, $v=2D_\theta\Delta$ and the centred Gaussian density $g_v$ of variance $v$. With the half-open fundamental domain $[0,P)$ the wrapped density is
\[
 h_\Delta(x,y)=\sum_{n\in\mathbb Z}g_v(y-x+nP).
\]
Indeed, the preimage of a measurable set is the disjoint union of its period translates. Integrating their contributions proves the formula and normalisation. On $|z|\le R$,
$(z+nP)^2\ge n^2P^2/2-z^2\ge |n|P^2/2-R^2$,
so a summable geometric bound gives local uniform convergence. The resulting continuous periodic density has a minimum at least $g_v(P/2)>0$ by choosing a centred representative.

With activation suppressed, the bond and orientation laws are independent. Require that other channels preserve viability through the window. An independent exponential threshold above $a_{\max}\Delta$ prevents activation whatever the path, where $a_{\max}$ bounds its rate. Thus, relative to the product of the uniform distribution on bond counts and uniform arc length, one can take

\[
 \eta=e^{-a_{\max}\Delta}(m+1)(2\pi)
 \min_{i,j}P_I^\Delta(i,j)
 \min_{\theta,\theta'}h_\Delta(\theta,\theta')>0.
\]
Take
\(B'=\{m\}\times J'\) for a closed subarc \(J'\) of positive length lying a positive distance \(\varepsilon\) inside \(J\). Starting there, suppress activation and require that no bond detach during \(\delta\). A maximal inequality for Brownian motion then gives
\[
 q\ge e^{-\mu_m\delta}
 \left[1-4\exp\!\left(-\frac{\varepsilon^2}{
                         4D_\theta\delta}\right)\right]>0
\]
for sufficiently small $\delta>0$. To verify the maximal estimate, lift the increment to $Z_t=\sqrt{2D_\theta}W_t$. For $u>0$ the independent normal increments make $M_t=\exp(uZ_t-D_\theta u^2t)$ a mean-one martingale. On a dyadic grid through $\delta$ partition a crossing of $z>0$ by its first crossing time. On each part the conditional mean of $M_\delta$ at that time is at least $\exp(uz-D_\theta u^2\delta)$. Summing gives crossing probability at most $\exp(-uz+D_\theta u^2\delta)$. Use nested grids, continuity and $z\uparrow\varepsilon$ for the event $\sup Z_t\ge\varepsilon$, then set $u=\varepsilon/(2D_\theta\delta)$ and repeat for $-Z$. This gives the stronger factor two in place of four. Independence supplies the no-detachment factor. For $m=0$ take $\mu_0=0$.

This calculation concerns the two displayed coordinates. A full-state minorisation needs a common measure on the other coordinates as well. A projected bound suffices when it holds uniformly given every hidden history with corresponding funding and activation guarantees. For instance, an unbounded cumulative waste counter generally precludes a common full-state bound. Also, for $m>0$ alternating along one bond edge has positive probability for arbitrarily many jumps in any positive window. A fixed finite reserve and bounded total inputs cannot support a strictly positive work cost per jump with those constant rates on all paths. An open realisation can consume one supplied packet per event, exporting its spent form at that jump. With a capped source, recompute the killed kernel with its actual guards. This example certifies the activation mechanism under the stated supply and persistence assumptions. Execution still requires the separate episode witness.

\begin{prop}[A structural obstruction to model formation]\label{loc:core-physical-5869}
\label{prop:hybrid-model-obstruction}
Suppose a set of required sensor, memory, or readout component species
has zero count at the model-free initial state, and the zero-count face
is invariant under every intrinsic paid reaction and transport channel.
If every state satisfying Definition~\ref{def:physical-self-model}
requires a positive count of at least one such component, then
\(\Pr(T_K<\infty)=0\), even when the material lineage persists forever
and has unlimited external fuel under that fixed generator. In
particular, life and adaptive reflex control alone cannot imply
spontaneous self-model formation.
\end{prop}
\begin{proof}\label{loc:core-physical-5881}
On every bounded interval, induction over the almost surely finite jumps, including the continuous segments between them, preserves the invariant face. Intersect these events over integer horizons. No state in $K$ belongs to this face. The argument includes every permitted fuel state.

\end{proof}

\subsubsection{Approximate predictive-state necessity without a finite plant}

Consider a controlled strong Markov material process with a physically connected focal lineage.
Let \(\mathcal H\) consist of all reachable histories through which that lineage survives.
For each history \(h\), finite action word \(a\), and measurable joint
future event \(E\) over a declared horizon, let
\(Q_h^a(E)\) be the true subprobability of \(E\) \emph{and} survival
of that same lineage. Define
\[
 d_Q(h,h')=\sup_{a,E}|Q_h^a(E)-Q_{h'}^a(E)|.
\]
The action and event interface is declared in advance. Histories on
incompatible interfaces are not compared by this metric.
The counterfactual family is fixed before the controller is tested.
It may include unchosen actions and joint resource/environment events.
The metric is on predictive-law equivalence classes of histories, not
on the syntax of a controller.

\begin{thm}[Robust predictive-state packing bound]\label{loc:core-physical-5904}
\label{thm:hybrid-packing}
Fix \(0\le\gamma<1/2\) and \(0\le\epsilon<1/2\). For each query
\((a,E,r)\), where \(r\in\mathbb Q\cap[0,1]\), a physical comparison
offers the lineage a branch whose survival probability is
\(Q_h^a(E)\) and a calibrated branch with survival probability
\(r\). Suppose the controller's deterministic complete pre-query decision state
\(m(h)\), including its currently sensed own variables, is the only
history-dependent input to its choice. Whenever the two branch
probabilities differ by more than \(\gamma\), it selects the
higher-survival branch with probability at least \(1-\epsilon\).
Then any two histories with \(d_Q(h,h')>2\gamma\) must have distinct
physical decision states. If the reachable law family contains \(N\)
members whose pairwise distances exceed \(2\gamma\), the controller
needs at least \(N\) decision states and at least
\(\lceil\log_2N\rceil\) bits in a binary encoding of its complete
query-time state. If such
packing numbers are unbounded at the demanded resolution, no finite-state controller satisfies all the comparison requirements. The conclusion concerns distinguishable records and permits an action table with no executed counterfactual readout.

\end{thm}
\begin{proof}\label{loc:core-physical-5925}
For \(d_Q(h,h')>2\gamma\), some action word and event have
probabilities \(p=Q_h^a(E)\) and \(p'=Q_{h'}^a(E)\) differing by more
than \(2\gamma\). Assume \(p<p'\). Choose a rational
\(r\in(p+\gamma,p'-\gamma)\). At \(h\), the calibrated branch is
better by more than \(\gamma\). At \(h'\), the physical branch is
better by more than \(\gamma\). If \(m(h)=m(h')\), the controller
receives the same query and complete decision state in both cases,
so it must assign the same probability \(z\) to the physical branch.
The two performance requirements would simultaneously impose
\(z\le\epsilon\) and \(z\ge1-\epsilon\), impossible for
\(\epsilon<1/2\). Pairwise separation and the binary state bound
follow.

In fact the exact abstract memory requirement for a finite set of histories, with an encoder supplied before the query, is the chromatic number of the graph joining pairs at distance strictly greater than $2\gamma$. Necessity follows from the same rational threshold. For a given colour class, choose the physical branch if some history in the colour has probability greater than $r+\gamma$. No other member can then have probability below $r-\gamma$. If there is no such history then no member requires this choice. This constructs a valid decision for each colour. The packing bound need not be tight. For example, use a single-step horizon with one common symbol on survival. Give each edge of a five-cycle its own action with survival probabilities $1,0$ on its oriented ends and $1/2$ elsewhere. For $\gamma=1/4$ only adjacent vertices are separated by more than $2\gamma$. The largest packing has two vertices and the cycle requires three colours. A physical implementation also has to produce and update that encoding.

A stochastic encoder judged on its average performance need not obey the deterministic state bound. For the three-vertex complete graph with these probabilities, encode the three histories using a single bit with respective probabilities $0,1/2,1$ of taking the value one. For the survival event, a query at a threshold in $(1/4,3/4)$ requires opposite responses only at the two ends of the selected edge. For the two deterministic endpoints read the bit in the appropriate orientation. For a deterministic endpoint paired with the fair bit choose the deterministic endpoint's answer with probability $2/3$ on its bit and choose the other answer on the opposite bit. Both success probabilities are at least $2/3$. For thresholds outside the open interval the required answer, if any, is the same across all histories.

\end{proof}

A niche may require only the choice of a directly observed safe action, without any comparison queries. Different laws for unchosen actions can then be invisible to an optimal reflex. The
model-free reflex of Proposition~\ref{prop:reactive-model-counterexample}
can therefore survive. Theorem~\ref{thm:hybrid-packing} specifies what
additional challenge diversity forces a predictive state. To obtain
the strict unified self-model of Definition~\ref{def:physical-self-model},
one must further verify its physical own-sensor connector, online paid
update, joint readout for unchosen actions, and selective intervention
on the readout-to-revision coupling. A table that executes all of those
operations qualifies as an implicit model. A policy-only table does not.

\subsection{Assembly of the continuation model from an initially model-free core}\label{ext:7428}
\label{sec:model-assembly-extension}

The finite graph test can be applied to paid attachment rules. We first specify which model those rules must be able to assemble.

Consider a finite, fully observed (or finite-belief-state) open plant with
finite material states \(S\), actions \(A\), environmental regimes \(Z\), and
a rational Markov kernel
\(P((s',z')\mid(s,z),a)\) that includes environmental regime changes.
Specified external intervention sequences may equivalently be included among
the action inputs. Failure is absorbing. The
focal lineage connector, the identity of the physically connected lineage,
and its power, maintenance, and reviser stocks are among the observed state
coordinates. The reserved circuit-slot occupancy and damage states are also
coordinates of \(S\). Fix a finite continuation
horizon \(T\). The plant includes a physically reserved circuit slot. The work cost per occupied cycle \(\mu_C\) and the rates of damage and repair
are fixed by the slot and independent of the circuit assembled in
it. The empty slot follows the model-free \(\mu_0\) dynamics, and unused
allocation is dissipated. Require that the action-conditioned transition law of every represented post-assembly coordinate is fixed independently of the circuit installed. Equal slot costs alone leave open, for instance, a circuit-dependent ancillary output that changes this law. For a finite belief interface, also require rational beliefs or rational conditional trajectory laws. A rational identity transition for an unseen bit with irrational prior would otherwise violate rationality. Start with no assembled register at $m=\bot$.

\begin{lem}[Finite synthesis of a self-indexed joint continuation circuit]\label{loc:core-physical-5976}
\label{lem:model-circuit-synthesis}
For this post-assembly plant and horizon \(T\), a finite circuit \(C_T\), built from
universal finite logic and memory primitives, computes the complete rational
joint law of the focal lineage's future material trajectory for every
action sequence of length at most $T$, from the current own-state input and regime observations, including the sufficient belief state when that interface is used.
It can also compute survival probabilities. From a state in a controlled invariant finite core \(\mathcal B\), when the horizon includes an epoch, it can choose an action giving next-epoch return probability one. Here an action may stand for a complete epoch rule. If the rule adapts within the epoch, evaluate its finite decision tree by summing the probabilities of its compatible paths. For a belief state, the choice must be admissible throughout the information state. The claim is one of
finite constructibility, not a bound on circuit size, assembly probability,
or work cost.
\end{lem}
\begin{proof}\label{loc:core-physical-5986}
The set of initial own states, regime values, action sequences of length at
most \(T\), and future trajectories is finite. For each tuple, multiply the
finitely many rational transition probabilities along the trajectory and sum
over the trajectories constituting the requested joint event, averaging over initial states when a belief is used. Summing the last step first proves normalisation by induction. Encode inputs and exact rational outputs in finite binary strings. For each output bit, take the disjunction of the matching inputs giving one, identifying each input by the conjunction of its literals. Repeated inputs to NAND give negation, so NAND implements both operations. Supply constant wires for empty cases, sufficient fanout and powered latches. An input port physically
wired to the focal lineage's own resource sensors selects the corresponding
table row. The same calculation for all action sequences computes the
counterfactual joint family and its survival projection. It also checks
next-epoch membership in any specified finite core and selects a certified
action when one exists. No model is assumed
as an initial active component.
\end{proof}

\begin{assumption}[General reaction rules for funded circuit assembly]\label{loc:core-physical-5999}
\label{ass:generic-circuit-grammar}
After a model-free renewable core \(\mathcal B_0\) forms, it has access to a
finite stock or feed of primitive gate, latch, wire, and sensor-connector
materials. The primitive types form a universal Boolean grammar across
slot sizes. This plant has finite slot capacity \(L_*\), at least the
length of the particular circuit \(C_T\), and positive-rate legal
assembly words up to that capacity. Use a finite sufficient state for the slot, supply and host. No target
word or blueprint is supplied to the assembler. At each partial word,
internally powered attachment reactions compete at positive finite rates.
For a finite legal word $w=(w_1,\ldots,w_L)$, let $p_i>0$ bound from below the conditional probability of executing the required next attachment on every reached prefix. With constant desired rate $\lambda_i>0$ among total rate $\Lambda_i$ and viability through the first reaction, take $p_i=\lambda_i/\Lambda_i$. Include environmental events, turnover and fatal reactions in that total. A finite slot $t_i>0$ gives instead
\[
 p_i=\int_0^{t_i}\lambda_i e^{-\Lambda_i t}\,dt
    =\frac{\lambda_i}{\Lambda_i}(1-e^{-\Lambda_i t_i}).
\]
Use the actual conditional probability when other hazards intervene. Each completed word is eligible for connection and energisation
at the \emph{next epoch boundary}, after the host has replenished the resources spent on assembly. The generic slot retains whichever circuit
was assembled. It neither recognises a target word nor uses an oracle to reset other words. A focal sensor connector, when present in a circuit word,
is physically wired to the same material lineage that supplies assembly
work. The core begins with \(m=\bot\), not an active model.
\end{assumption}

\begin{thm}[Endogenous formation of a funded model across lineages]\label{loc:core-physical-6024}
\label{thm:endogenous-model-appearance}
Suppose each independent model-free core makes one assembly trial whose
cumulative cost through every reaction prefix is at most \(A_*\) reserve work, disables at most
\(\mathbf D_q\) active maintenance components and \(\mathbf D_u\) active
revision components, and preserves the same material lineage. A sufficient
regular-class condition for keeping each core safe through that trial and
one switching epoch is
\begin{align*}
 E&>\rho+\mu_0+A_*,
 &\mathbf Q&>\mathbf d+\mathbf D_q,
 &\mathbf U&\geq\mathbf r+\mathbf D_u,\\
 H(g-\mu_0)&\geq\rho+A_*,
 &H\mathbf a&\geq\mathbf d+\mathbf D_q,
 &H\mathbf b&\geq\mathbf r+\mathbf D_u .
\end{align*}
Assume the assembly cost is incurred before operation, with cumulative losses measured from the initial caps. Include waiting, upkeep and the physical delay before connection. The weak inequality for the reviser permits a zero remainder only if the physical guard allows it. Require strict positivity for any component that must remain active. After payment, compatible operations deliver the stated gains up to their caps, with the route kept viable during assembly. Let the reserved
slot have enough capacity for the finite circuit word \(w\) synthesised
in Lemma~\ref{lem:model-circuit-synthesis}, and let the completed plant, including its fixed slot work debit \(\mu_C\)
and circuit-repair coordinates, enter a physically support-closed safe
core whose materially implemented selector is executed by that circuit
and keeps every enabled
transition in that core. In the deterministic regular subclass, the
post-assembly renewable-core inequalities certify this condition. For a stochastic plant, it must be checked on the full transition support. On
connection, require the circuit-integrity coordinates to enter that
core, while host work and reviser stocks are replenished to their
epoch-boundary caps. Let \(T\) cover at least one full environmental
epoch and include at least two represented action paths. Require a
reachable matched state in which selectively changing the completed
circuit's own counterfactual readout, at fixed plant state and
observations, changes a revision or preparatory choice. The circuit
physically executes that readout, uses the intervention-tested focal
connector of Definition~\ref{def:physical-self-model}, updates the readout from its own material
sensors at the stated work debit, and selects a safe revision by
evaluating its action-conditioned return probabilities. Conditional
on completion of the exact target word, let \(\alpha_{\rm conn}>0\)
be a lower bound under the actual pre-activation dynamics for safe
waiting, physical connection and energising, and entry into that
post-assembly safe core. This factor is one only when the wait and
connection are themselves support closed. Then
each initially model-free core assembles an active, unified, self-indexed,
action-conditioned continuation circuit and can sustain it with
probability at least
\[
 s=\alpha_{\rm conn}\prod_{i=1}^{L}p_i>0.
\]
Among \(M\) independent such cores, the probability that at least one
assembles and maintains the circuit is at least \(1-(1-s)^M\), tending to
one as \(M\to\infty\). If each of \(M\) independent passive initial systems
first forms a renewable model-free core with probability at least $p_B>0$, and the same conditional trial bound holds on its live exits, this becomes $1-(1-p_Bs)^M$. These population bounds rely on the specified generative and funding conditions.

\end{thm}
\begin{proof}\label{loc:core-physical-6076}
Lemma~\ref{lem:model-circuit-synthesis} constructs a finite word \(w\)
for the post-assembly plant. The generic grammar enables each primitive
attachment of that word with positive rate. By the chain rule for the
successive reached prefixes, the word has probability at least $\prod_i p_i$. Conditional safe waiting, connection and activation contribute at least $\alpha_{\rm conn}$, giving the stated $s$.

For a cap $c$, a cumulative initial cost $u$ within the given envelope and a delivered net gain $v\ge0$, induction gives stock $\min(c,c-u+jv)$ after $j$ compatible operations. This is at least $c-u$ and equals $c$ by $H$ if $Hv\ge u$. Apply the calculation in turn to $g-\mu_0$, the coordinates of $\mathbf a$ and those of $\mathbf b$. The entry guards hold before the first gain. An unbounded wait with ongoing maintenance needs separate supply or a timed probability bound.

After connection, the selector keeps the full state in the core at each step almost surely. Include all intermediate hazards and circuit failure states in that support test. A countable union of null exits gives persistence. The paid sensor update, joint readout, two action paths and matched causal choice certify use. A particular episode requiring an actual environmental change still needs that change. Independence across initial systems gives the upper bound on the probability that all trials fail, $(1-s)^M$. For a passive start, multiply its precursor probability by the conditional trial bound before taking the product across systems.

\end{proof}

\begin{cor}[Direct passive-to-model formation in catalytic networks]\label{loc:core-physical-6088}
\label{cor:catalytic-birth-to-model}
Let the passive precursor network satisfy Theorem~\ref{thm:catalytic-birth},
so its probability of reaching the assembled \(B_{\rm full}\) before
dispersal is at least the explicit rate-dependent bound \(\beta\) in
\eqref{eq:assembly-lower-bound}. Suppose \(B_{\rm full}\) also satisfies
the local revisability predicate of Definition~\ref{def:local-stochastic-life}.
Assume the word \(w=(w_1,\ldots,w_L)\) of
Lemma~\ref{lem:model-circuit-synthesis} is legal in the generic
primitive grammar. The assembler need not know which circuit
the word forms. To call this a self-model, also
require two represented action paths, work-paid online own-state
updating and counterfactual readout, and a reachable state where a
selective readout intervention changes physical choice. Otherwise
the bound establishes only formation of a continuation predictor.
Assume the already accepted fuel and
ongoing work transduction provide enough reserve for every prefix of its
\(L\) attachment reactions, and that bounded attachment damage leaves every
indispensable component positive. If the required attachment at prefix
\(i\) has rate \(\lambda_i>0\) among total finite outgoing rate
\(\Lambda_i\), and the completed circuit can remain viable through a
bounded wait \(\Delta\) to the next epoch boundary with total event
hazard at most \(\Lambda_{\rm wait}\), assume a positive-rate activation
reaction there competes at rate \(\nu>0\) among total rate
$\Lambda_{\rm act}$. Assume all attachment and activation races run to their first event while viable and include all competing hazards. Otherwise replace each ratio by its finite-window factor from Assumption~\ref{ass:generic-circuit-grammar}, or by its actual conditional lower bound. Let the wait start at completion of the last prefix. Put
\(p_{\rm act}=e^{-\Lambda_{\rm wait}\Delta}\nu/\Lambda_{\rm act}>0\),
which includes the no-event wait and the activation race. Then from
the original passive state,
\[
 \Pr(\text{an active self-indexed continuation circuit forms before
 dispersal})\ \geq\ \beta s'p_{\rm act},\qquad
 s'=\prod_{i=1}^{L}\frac{\lambda_i}{\Lambda_i}>0.
\]
Among \(M\) independent passive initial systems, the probability of at
least one such formation is at least \(1-(1-\beta s'p_{\rm act})^M\). This formation
result does not identify \(B_{\rm full}\) with the deterministic resource
core \(\mathcal B_0\). If the assembled model state lies in the stochastic
safe kernel \(K\) of Theorem~\ref{thm:stochastic-kernel}, with the model's
selector and costs included in its physical state \emph{and} that selector
actually implements a support-closed gate on \(K\), the resulting lineage
persists almost surely. Otherwise the corollary asserts formation only.
\end{cor}
\begin{proof}\label{loc:core-physical-6129}
The catalytic-assembly theorem supplies the event of reaching
\(B_{\rm full}\) with probability at least \(\beta\). Conditional on that
event, the bounded work and damage assumptions keep every target prefix
physically enabled and safe. In a one-site-per-component catalytic apparatus,
this requires zero disabling of indispensable components during assembly,
or redundancy added before the trial. The exponential-race probability of
the specified sequence is the product \(s'\). Competing decay, dispersal and environmental changes are included in each denominator \(\Lambda_i\).
The no-event wait and activation race together contribute
\(p_{\rm act}\). Multiply conditional
probabilities and then use independence across initial
systems. Membership in the kernel together with implementation of the stated support-closed gate gives
almost-sure continuation by Theorem~\ref{thm:stochastic-kernel}. Local
revisability alone does not.
\end{proof}

\begin{cor}[Within-lineage appearance under safe physical turnover]\label{loc:core-physical-6146}
\label{cor:within-lineage-assembly}
Suppose that, almost surely on paths without the intended success, a model-free lineage returns to an empty assembly slot and a viable resource core infinitely often. Require nonanticipating opportunity times with prior outcomes resolved before the next start. This return is
caused by physical turnover that does not select by circuit word and includes completed non-target circuits. Its
work, maintenance, and reviser costs are included in the safe-core budget.
If each reached opportunity has conditional success probability at least $s>0$ given its past, success occurs almost surely. If success means producing the word, the conclusion concerns assembly alone. To conclude maintained operation, include safe waiting, paid activation and entry into a support-closed operating class in the success bound. That class must prevent turnover from clearing the active circuit.

\end{cor}
\begin{proof}\label{loc:core-physical-6155}
Condition at the next reached start. The probability of reaching and missing the first $N+1$ opportunities is at most $1-s$ times that for $N$. The event of never succeeding is contained, up to null sets, in each such event. Its probability is bounded by $(1-s)^N$ for every $N$ and hence is zero. Assembly followed by certain disconnection would satisfy a word-production requirement without establishing operation.

\end{proof}

\begin{cor}[Selection after physical appearance]\label{loc:core-physical-6160}
\label{cor:birth-to-model}
Set $w=p_Bs$ for independent passive-start lineages. Suppose those assembling and maintaining the model survive and retain it through $K$ challenges with certainty, while every other type survives each next challenge with conditional probability at most $r<1$. Sample an initial individual and condition on its survival. Its probability of carrying the model is at least
\[
 \frac{w}{w+(1-w)r^K}\longrightarrow1.
\]
Here $w$ is a lower bound on initial model mass. An equally informed reactive lineage surviving surely would violate the competitor hypothesis.

\end{cor}
\begin{proof}\label{loc:core-physical-6170}
The theorem on core entry and assembly shows that the initial probability of carrying the model is at least \(w\).
Survival of a lineage carrying the model has probability one and competing survival is at most \(r^K\).
Bayes' rule gives the displayed expression, which is increasing in
the initial modelled fraction.
\end{proof}

\begin{remark}[Limits of the assembly result]\label{loc:core-physical-6177}
\label{rem:no-universal-model-assembly}
Other circuits can fail on later challenges, remain viable or realise equivalent models by another encoding. The bound $s$ for one core can be very small. A missing latch, wire connection or other indispensable operation may preclude the target entirely.

\end{remark}

\subsection{When a continuation model is forced by counterfactual demands}\label{ext:7702}
\label{sec:model-necessity-extension}

A direct sensor can sometimes supply the entire decision. The resource balance shows what an additional forecast costs in that case.

\begin{prop}[Adaptive responses without an explicit self-model]\label{loc:core-physical-6188}
\label{prop:reactive-model-counterexample}
Start from full stocks in the regular two-regime resource class and let the current regime \(z\) be
directly observed by an intrinsic ligand gate. Take \(E=12\), \(H=4\),
\(g=2\), \(\rho=4\), \(\mathbf Q=(6,6)\), \(\mathbf d=(4,4)\),
\(\mathbf a=(2,1)\), \(\mathbf U=(5,5)\),
\(\mathbf r=\mathbf b=(1,1)\). The model-free physical rule
\(c\leftarrow z\) preserves the same lineage through every infinite
regime sequence and enlarges its viable histories relative to fixed
\(c\). An equally informed controller that constructs the full
action-conditioned continuation law can make exactly the same route choices
with work cost \(\mu_C=1\). If its cost is \(\mu_C=2\), it fails under
indefinite alternation while the reflex survives. Thus a lineage can respond to the sensed regime and survive changes that defeat a fixed route without an explicit future distribution, and adding one is not automatically beneficial.
\end{prop}
\begin{proof}\label{loc:core-physical-6204}
The direct observation makes the required route \(c=z\) available to the
reflex without a register of counterfactual laws. With \(\mu_0=0\),
\(H(g-\mu_0)=8\geq4=\rho\), \(H\mathbf a=(8,4)\geq\mathbf d\),
and \(H\mathbf b=(4,4)\geq\mathbf r\). The startup conditions also hold.
Theorem~\ref{thm:renewable} gives persistence through every regime sequence.
A fixed mode has no compatible uptake under permanent mismatch and recurrent damage exhausts a required stock. Thus the
reactive gate strictly expands the set of challenges the lineage can survive. With
\(\mu_C=1\), the work balance is still \(H(g-\mu_C)=4=\rho\), so the
same behaviour persists. With \(\mu_C=2\), that balance is zero. Repeated
switching consumes reserve until the finite store cannot pay another
revision. The difference is physical cost, not access to the regime signal.
\end{proof}

Even complex finite records of observable behaviour can be duplicated by a history
lookup table (Proposition~\ref{prop:no-behavioral-model-certificate}). The following theorem therefore
states the richer decision family under which a predictive state is
necessary, without claiming a unique circuit syntax.

Fix a finite action alphabet \(\mathcal A\), a finite common set
\(\mathcal I_T\) of focal-query indices including \(\star\), and a
finite set of reachable plant information states. Every index in
\(\mathcal I_T\) must be physically connectable for the comparison
challenge at every reachable history being compared. Otherwise the
conclusion applies only to the common enabled queries. For each
\(1\le n\le T\), fix a finite joint material-trajectory
alphabet \(\Omega_n\), including its alive/failure and declared
work, maintenance, revision, regime, and route coordinates. Events
\(B\) range over the full algebra \(2^{\Omega_n}\). These finite
interfaces are part of the challenge specification. In particular,
unbounded ancestry identifiers outside \(\mathcal I_T\) are not silently
included in the query family.

For an internal history \(h\), a focal index \(\ell\in\mathcal I_T\),
and each integer \(1\le n\le T\), let
\(P_{h,n}^{\ell,a}(B)\) be the true probability of an event \(B\) in
the joint future material trajectory over the next \(n\) steps when the complete action sequence \(a=(a_1,\ldots,a_n)\) is imposed by intervention. The
special focal symbol \(\star\) means the lineage physically wired to
this controller at history \(h\). Its identity is not supplied in a
\(\star\)-query. Define the viable-continuation subprobability
\[
 Q_{h,n}^{\ell,a}(B)
 =P_{h,n}^{\ell,a}\bigl(B\cap\{\tau_D>n\}\bigr).
\]
The horizon equals the action-word length. No unspecified policy is
needed after an intervention ends. For the finite fully observed or
finite-information-state plant, let \(V\) contain all attainable
numbers \(Q_{h,n}^{\ell,a}(B)\) over reachable information states,
focal indices including \(\star\), \(1\le n\le T\), full action words,
and joint events. The set \(V\) is finite by the declared interfaces.
Its elements need not be
rational. For each distinct pair \(p<q\) in \(V\), choose one rational
number \(r_{p,q}\in(p,q)\), and put
\(R_*=\{r_{p,q}:p,q\in V,\ p<q\}\). This is a finite family of
calibrated rational benchmarks.

A \emph{continuation comparison challenge} offers a physical branch
that executes the complete word \(a\) and uses an end-of-horizon gate
at step \(n\) to preserve the focal lineage precisely when it is still
alive and event \(B\) occurs. Its survival probability is
\(Q_{h,n}^{\ell,a}(B)\). The other branch is an independently powered
calibrated lottery with known rational survival probability
\(r\in R_*\). The device receives query \((n,\ell,a,B,r)\) after
writing its internal decision state \(m(h)\), with no further
information about \(h\). The finite query family includes every
\(1\le n\le T\), all full action words of that length, all joint
future events within that horizon, all physically connectable focal
lineages, the unlabelled \(\star\)-query about the currently connected
lineage, and all thresholds in \(R_*\). These reference branches are a
defined physical challenge class.

\begin{thm}[Predictive-state necessity under a complete comparison family]\label{loc:core-physical-6276}
\label{thm:predictive-state-necessity}
Suppose a physically realised controller selects the higher-survival branch
for every continuation comparison challenge at every reachable history,
whenever the branch values differ, with all history dependence confined to a deterministic pre-query state $m(h)$.
Then \(m(h)\) determines the complete family of joint,
action-conditioned viable-continuation laws
\(\{Q_{h,n}^{\ell,a}\}_{1\le n\le T,\ell,a}\) on the declared common
physical query interface, including the unlabelled, physically connected
focal lineage. Consequently there is a decoder from its active decision
state to the joint predictive-law class of its own viable continuations.
This does not establish an executed readout, own-sensor connector,
work-paid updating, or selective register-to-choice intervention of
Definition~\ref{def:physical-self-model}. Those remain separate
physical premises. An equally successful reactive implementation
must distinguish the same queried predictive classes but may do so
without a self-model readout. Nothing follows about unqueried lineage
identities, finer material events, a particular circuit syntax, or
subjective experience.
\end{thm}
\begin{proof}\label{loc:core-physical-6296}
Suppose two reachable histories \(h,h'\) produce the same physical
decision state but different joint viable-continuation laws on the
common query interface. Some \(n\), focal index \(\ell\), full
action word \(a\in\mathcal A^n\), and joint event \(B\) have
probabilities \(p\ne p'\). Choose the rational separator
\(r_{\min(p,p'),\max(p,p')}\in R_*\).
The correct branch choice for query \((n,\ell,a,B,r)\) differs
at \(h\) and \(h'\), while the controller sees the same internal
state and the same query. It must therefore choose identically,
a contradiction. Thus histories mapped to one decision state have
the same viable-continuation probability for every declared query.
Define the decoder on each reachable decision state by that common
family. The decoder recovers queried joint events even when the marginals alone fail to determine them. The unlabelled \(\star\)-queries concern the connected lineage without prescribing how the controller identifies it. Applying the same argument after each new
observation forces a decision-state change whenever a queried
continuation law changes. These distinctions are causally relevant
to the stipulated comparisons. A lookup or arithmetic circuit can
encode them without physically generating the joint law as a readout.
The theorem does not reconstruct trajectories after focal-lineage
failure, because no end gate can restore that lineage.
\end{proof}

\begin{cor}[Material memory lower bound]\label{loc:core-physical-6318}
\label{cor:predictive-memory}
If the reachable histories in Theorem~\ref{thm:predictive-state-necessity}
induce \(N\) distinct joint viable-continuation-law families, an exact controller
for the complete comparison family must have at least \(N\) distinguishable
physical decision states. Any fixed-width binary encoding therefore needs at least
\(\lceil\log_2N\rceil\) bits. A flat lookup with externally supplied law class attains this information bound. A recursive implementation additionally requires histories in the same class to update to the same class under each common observation and action, or it must distinguish the necessary refinements.

\end{cor}
\begin{proof}\label{loc:core-physical-6327}
The theorem forbids two histories with different continuation laws from
sharing one decision state. Choose one reachable history from each of the \(N\) law classes.
Their physical decision states must be pairwise distinct. A binary register of \(b\) bits has at
most \(2^b\) states, giving \(2^b\geq N\).
For recursive use, a state map admits an update if and only if equal current states imply equal next states under each common enabled input. Necessity follows by substitution. For sufficiency, choose a representative where defined for each state and input, evaluate its successor and assign unused combinations arbitrarily. If availability is decided from the state, it too must agree within each class.

Equality of truncated laws need not suffice. Let two past cues determine hidden phases that both emit zero at the next step, then one and two respectively, followed by zeros forever. Take $T=1$, certain survival, one action and identical resource and focal fields. The queried symbol omits the phase. The initial queried laws coincide but the laws after the common next zero differ. Three next-symbol laws therefore need at least four recursively distinguishable states. This example relies on the stated restriction of the symbol alphabet.
\end{proof}

\begin{remark}[Scope of necessity and the phenomenal bridge]\label{loc:core-physical-6337}
The comparison family may be absent from an actual niche. Even with this family, a lower bound on retained information leaves open the physical readout, connector, update and causal-use requirements of Definition~\ref{def:physical-self-model}. A further assignment of experience is a separate premise.

\end{remark}

\subsection{When does prediction justify its cost?}\label{ext:7872}
\label{sec:v6-costed-intelligence}

Theorem~\ref{thm:predictive-state-necessity} identifies information that
must be retained for its complete comparison family. It does not show
that a physically executed self-model is uniquely necessary or selected.
The distinction between an internal law readout and a compiled
action rule must therefore be tested at matched information and
material cost. Minimal predictive-state results already exist for
stochastic processes
\citep{histCausal},
and predictive representations of controlled systems are established
\citep{histPredictive}.
Here we compare the costs of implementing these representations in the same physical system.

\begin{prop}[Finite-policy compilation obstruction]\label{loc:core-physical-6358}
\label{prop:v6-policy-compilation}
Fix a finite horizon, finite observation and action alphabets, and a
finite set of reachable information histories \(\mathcal H\). For any
funded self-model controller \(M\) with action policy
\(\pi_M:\mathcal H\to\mathcal A\), there is a reactive history
controller \(R\) that stores the current history and implements
\(\pi_R(h)=\pi_M(h)\), without physically generating the
counterfactual-law readout of Definition~\ref{def:physical-self-model}. Thus on every matched history input
the two choose the same action. Policy behaviour alone cannot identify
an executed self-model.

We can order the survival probabilities when the resource dynamics separate as follows. Partition the plant state as
\((z,r)\), where \(z\) contains nonresource dynamics and common
observable cues, and \(r\) is the vector of work and integrity
stocks. Before failure, under common environmental noise \(U_t\),
suppose \(z_{t+1}=f(z_t,a_t,U_t)\) and
\(r_{t+1}=r_t+h(z_t,a_t,U_t)-d_{i,t}\), with the first update
independent of \(r_t\). Suppose the safe set is an upper set in
\(r\), \(R\) can compute and use a virtual \(M\) ledger from the
common measured transactions, and the compiled controller's total
measured debit, including this computation, obeys \(d_{R,t}\le d_{M,t}\) coordinatewise at
each matched transaction and at each tested prefix, including prepayment, with the same intermediate credit schedule. Start at the same nonresource state and equal resources, with matched initial observations. Require that the reference action stays enabled at the larger stocks whenever the reference survives. Then \(R\)'s survival probability is at
least \(M\)'s at every horizon. Consequently no purely behavioural advantage of an
explicit self-model follows for the unrestricted class of equally
informed finite reactive controllers. A selection theorem needs a
measured or derived cost, accuracy, or adaptation-time separation.
\end{prop}
\begin{proof}\label{loc:core-physical-6388}
Use a state for each reachable history and an edge to its extension for each possible observation and action. Output $\pi_M(h)$ in that state. The finite controller reproduces the choices without computing alternative trajectory laws. In the resource-separable case the paid virtual ledger supplies the reference inputs. Couple the environmental noise. Until the reference system fails, the actions agree and so do the $z$ coordinates. Subtracting stock equations gives the previous difference plus $d_{M,t}-d_{R,t}$, coordinatewise nonnegative by induction. Apply the test also at each prepayment. Since the safe set is upward closed, survival of the reference system implies survival of the compiled system. An exact-stock guard or an unobservable reference debit could spoil this argument. The memory and computation cost of the lookup must be checked separately.

\end{proof}

The material trade-off can be calculated exactly in a declared class.
At each of \(n\) independent challenges, the controller first pays
its overhead and route-revision cost from the on-board store. A correct route then collects \(g\) units of work. A wrong route enters
absorbing failure. Controller \(i\in\{M,R\}\) pays additional
per-challenge work \(\mu_i\) and, conditional on reaching a challenge,
chooses the correct route with probability \(p_i\), independently of
earlier challenge errors. Write \(E\ge e_0\) for the store capacity,
\(e_{\min}\) for the physical threshold, and \(b_i=g-\rho-\mu_i\)
for the net gain of a correct step before any spill. On a correct,
funded path the store obeys
\[
 e_{j+1}=\min\{E,e_j+b_i\},\qquad
 e_j=\min\{E,e_0+j b_i\}.
\]
Excess above \(E\) is exported.  For \(n\ge1\), define the indicator of adequate funding both at prepayment and after operation
\[
F_i(n)=\mathbf1\!\left\{\begin{aligned}
&e_0+\min(0,(n-1)b_i)>e_{\min}+\rho+\mu_i,\\
&e_0+\min(0,nb_i)>e_{\min}
\end{aligned}\right\}.
\]

\begin{prop}[Cost--accuracy continuity threshold]\label{loc:core-physical-6412}
\label{prop:v6-cost-accuracy}
In this challenge class, for \(e_0>e_{\min}\),
\[
 \Pr_i\{\tau_D>n\}=F_i(n)p_i^n.
 \tag{\thesection-CI1}\label{eq:v6-cost-accuracy}
\]
When both implementations remain funded through \(n\), \(M\) has
strictly greater \(n\)-challenge survival exactly when \(p_M>p_R\).
If \(p_M=p_R\) and \(\mu_M\ge\mu_R\), the reactive implementation
weakly dominates at every horizon. Indefinite almost-sure survival
in this class requires \(p_i=1\), \(b_i\ge0\), and an affordable
first debit \(e_0>e_{\min}+\rho+\mu_i\). A positive
per-challenge error probability defeats it even when the work balance
is renewable. Thus a model's predictive benefit has to exceed its
material cost on a specified horizon or selection criterion, and
a need for information alone does not establish that intelligence emerges.
\end{prop}
\begin{proof}\label{loc:core-physical-6431}
If \(b_i\ge0\), the capped store is nondecreasing along a correct
funded path, with minimum \(e_0\) including the initial state.
If \(b_i<0\), the cap never binds and the store after \(j\) such steps
is \(e_0+j b_i\). Thus the minimum before the first \(n\) debits is
\(e_0+\min(0,(n-1)b_i)\), and the minimum over the initial state
and all \(n\) completed steps is \(e_0+\min(0,nb_i)\). These are exactly
the two guards in $F_i(n)$. Failure of either guard precludes survival. If they hold, multiplying the successive conditional probabilities of correctness gives $p_i^n$, proving \eqref{eq:v6-cost-accuracy}.
The finite-horizon comparisons follow immediately. If \(p_i<1\),
\(p_i^n\to0\). If \(b_i<0\), the finite store eventually crosses
the threshold. When \(p_i=1\), \(b_i\ge0\), and the first debit is
affordable, neither failure channel occurs.
\end{proof}

An equally informed reactive competitor could have $p_R=p_M$ and lower cost. Selection for a predictive mechanism requires an advantage after accounting for the errors, damage, work and delay of the competing implementations. Theorem~\ref{thm:predictive-state-necessity} constrains both architectures.

To isolate the role of memory, let a fair environmental bit be sensed
once before a delayed challenge and then removed from the current
cue. The safe route at the challenge equals that bit. A funded
one-bit model can retain the bit, generate both action-conditioned
material futures, and choose the safe route with probability one.
Assume the hidden bit is still fair given the entire current cue, survival to choice and any independent randomisation. A rule choosing the first route with probability $a$ succeeds with probability $\tfrac12a+\tfrac12(1-a)=1/2$ when it always makes a funded binary choice. Thus cue-only survival is at most $2^{-n}$ over independent repetitions, with equality when its own ledger permits all correct paths. A one-bit reactive memory can also retain the cue and choose correctly. The example isolates an advantage of memory over the current cue alone.

\section{Physical state and the revision frontier}\label{ext:8006}

We consider an active subsystem capable of revision. Its safe set and integrity threshold describe failure in this subsystem and do not define life or death in general. Protected dormancy and terminal
activity require the separate constitutive account of Section~\ref{ext:222}. The closure assumption below allows a changed constraint to undergo subsequent repair. It provides no general rule for transferring the role of a constraint under arbitrary reaction dynamics.

Once the open reaction process has entered a closed revision core, a useful coarse state at time \(t\) is
\begin{equation}
 s_t=(e_t,q_t,c_t,z_t,m_t,\ell_t).
 \label{eq:state}
\end{equation}
Here $e_t>0$ is the usable work reserve and $q_t>0$ is the integrity of the machinery maintaining configuration $c_t\in\C$. The regime is $z_t$ and any implemented model has state $m_t$. The lineage $\ell_t$ must be established through causal maintenance and replacement. Giving a new copy the same label would leave that condition unverified.

For an internal revision \(c_t\to c_{t+1}\), let \(\rho(c_t,c_{t+1})\geq0\) denote the work drawn from the same reserve that pays for ongoing operation. The coarse balance allows a zero debit. A transition counted as a paid material revision under Definition~\ref{def:physical-revision} must have a positive debit. Let \(\mu_t\geq0\) be the work required to update and use the ongoing model when one is present. A coarse balance is
\begin{align}
 e_{t+1}&=e_t+J(s_t,a_t)-P_{\rm run}(s_t,a_t)
                 -P_{\rm repair}(s_t,a_t)-\rho(c_t,c_{t+1})-\mu_t,\label{eq:ledger}\\
 q_{t+1}&=q_t+\operatorname{Repair}(s_t,a_t)
                 -\operatorname{Damage}(s_t,a_t).\label{eq:integrity}
\end{align}
Here \(a_t\) is the action. In \eqref{eq:ledger}, \(J\) is the work
delivered to the internal budget during the step, including work spent immediately and excluding any excess lost at the storage cap. In terms of \eqref{eq:physical-work-ledger},
sum the \(H_j\), add the increment of \(H_{\rm cont}\) and subtract
the increment of \(\Sigma_e\). Measure input and waste fluxes separately. Exports before delivery are already
excluded. The running and repair debits are \(P_{\rm run}\) and
\(P_{\rm repair}\). Include any other dissipation in the running
debit and any assembly work in the repair debit, each only once.
Repair and damage in \eqref{eq:integrity} measure changes in integrity.

For example, of four external work units in a matched transition,
store \(0\le g\le2\), spend \(0\le r\le1\) directly on repair and
export \(4-g-r\ge1\), including rejected allocations. Then
\(J=g+r\) and the repair debit is \(r\), leaving \(g\) for storage.
A mismatch depletes the reserve and damages machinery, with corresponding transfer to waste. Debit revision and model operations before collecting their gains. Section~\ref{sec:token} gives a conserved-token example. This accounting alone determines neither kinetics nor entropy production.

The survival set \(\Ssafe=\{s:e>0,\ q>0,\ \ell\text{ continues}\}\) is fixed by physical failure conditions independently of the system's predictions. The scalar \(q\) can be replaced by a vector recording the integrity of each indispensable component.

\begin{assumption}[Endogenous closure]\label{loc:core-physical-6482}
The constraint configuration \(c\) changes physical process rates, and the processes it enables repair the machinery that implements \(c\). Revision \(c\to c'\) is performed by the same continuing system, which pays \(\rho(c,c')\) from its own usable reserve. External rebuilding of a failed device does not count as self-revision.
\end{assumption}

For a fixed regime \(z\) and installed configuration \(c\), define its \emph{fixed-constraint viability set}
\begin{equation}
 \K_z^c=\{(e,q):\text{the endogenous operation with configuration }c
       \text{ keeps }(e_t,q_t)>0\text{ for all }t\geq0\}.
 \label{eq:kernel}
\end{equation}
Require uninterrupted lineage support as well as positive stocks. Specify the operating rule and, for stochastic systems, the mode of survival in this definition. Hold the other starting coordinates fixed or include them in the state if they affect feasibility. For a change $z\to z'$, let $\T_{z\to z'}^c$ contain states with a finite internally paid route to some $\K_{z'}^{c'}$ preserving the same lineage throughout. Fix the corresponding route criterion, such as a positive-probability path in a finite graph. The \emph{transition frontier} $\T_{z\to z'}^c\setminus\K_{z'}^c$ records cases in which changing the constraint gives access to persistence that holding it cannot provide.

The frontier measures the advantage of a possible change. Definition~\ref{def:v6-renewable-continuity} also tests repeatability. The basal assay of Theorem~\ref{thm:o16-basal-assay} concerns the continued existence of an individual.

The finite-state examples in Sections~\ref{ext:11947} and~\ref{ext:12012} give exact, nonempty frontiers and show how they depend on work, damage and the timing of revision.

\section{How a system models its own continuations}\label{ext:8051}

Use the future trajectory $\tau_{t:t+H}=(e,q,c,z)_{t:t+H}$ together with a lineage-continuation mark, unless that mark is already determined by these coordinates. Otherwise an external replacement can be indistinguishable from repair. Write $h_t$ for the observation and action history. An action-conditioned continuation model gives a joint law
\begin{equation}
 M_t^{\ell_t}(\tau_{t:t+H}\mid h_t,\operatorname{do}(a_{t:t+H-1})).
 \label{eq:selfmodel}
\end{equation}
Its self-index \(\ell_t\) binds those counterfactual futures to the continuing process physically realising the model. We call the model \emph{ongoing} when observations and actions update it and its outputs influence revision and ordinary operation. A \emph{unified} model represents the same lineage across actions and can retain the dependencies among variables relevant to those actions. Those dependencies may vanish in a particular environment.

One quantity the system can use to choose an action is the predicted probability of continuation
\begin{equation}
 V_t(a;H)=M_t^{\ell_t}\!\left(
       \tau_{t:t+H}\subseteq\Ssafe
       \,\middle|\, h_t,\operatorname{do}(a)\right).
 \label{eq:value}
\end{equation}
Here $a$ specifies a complete word or the initial action with a fixed subsequent policy. The controller can compare holding the present route with revising it under the same survival test.

\begin{definition}[Functional continuation geometry]\label{loc:core-physical-6516}
\label{def:geometry}
For a nonempty set of feasible policies $\Pi_H$ and a positive integer horizon $H$, let $T_{\rm fail}$ be the number of steps from the current time to the first exit of this lineage, possibly infinite. Use a single coherent trajectory law for each policy, with any intervening failures recorded. Define the modelled survival curve and optimised anticipated time by
\begin{align}
 S_t^{\ell}(\pi,h)&=M_t^{\ell}(T_{\rm fail}>h\mid h_t,\operatorname{do}(\pi)),\\
 \mathcal T_t^{\ell}&=\sup_{\pi\in\Pi_H}
       \sum_{h=0}^{H-1}S_t^{\ell}(\pi,h)
       =\sup_{\pi\in\Pi_H}\E_{M_t^{\ell}}
             [\min(T_{\rm fail},H)\mid h_t,\operatorname{do}(\pi)].
 \label{eq:continuation-time}
\end{align}
For an observation or an external event \(o\), define its \emph{functional valence} for this lineage as \(\Delta_t^{\ell}(o)=\mathcal T_t^{\ell}(M_{t\mid o})-\mathcal T_t^{\ell}(M_t)\), with the physical effects of the event included in the posterior transition law. The joint model distinguishes two observations by
\begin{equation}
 D_t^{\ell}(o,o')=\sup_{\pi\in\Pi_H}
    \operatorname{TV}\!\left(M_{t\mid o}^{\ell}(\tau\mid\operatorname{do}(\pi)),
                                  M_{t\mid o'}^{\ell}(\tau\mid\operatorname{do}(\pi))\right),
 \label{eq:content-distance}
\end{equation}
where \(\operatorname{TV}\) is total-variation distance on finite future trajectories. The ordered sequence of physical updates \(M_t^{\ell}\to M_{t+1}^{\ell}\) gives a lineage-centred temporal index. \(\mathcal T_t^{\ell}\) measures its predicted remaining continuation. These are mathematical functionals of a material model, not definitions of felt pleasure, sensory quality, or the flow of time.
\end{definition}

\begin{prop}[Continuation-time and information properties]\label{loc:core-physical-6537}
\label{prop:geometry}
For every fixed policy, \(S_t^{\ell}(\pi,h+1)\leq S_t^{\ell}(\pi,h)\). Suppose a costless observation leaves the plant unchanged and the controller can ignore it. Assume that each posterior model is obtained by conditioning the same prior model used for the expectation, that the optimum after observation is measurable and that the policy domain is unchanged. Then
\begin{equation}
 \E_o\bigl[\mathcal T_t^{\ell}(M_{t\mid o})\bigr]
       \geq \mathcal T_t^{\ell}(M_t).
 \label{eq:information-value}
\end{equation}
If an event leaves every policy-conditioned survival curve over the same feasible domain unchanged or lower, it has nonpositive functional valence. If it leaves them all unchanged or higher, it has nonnegative functional valence. These results refer to the \emph{same} physical lineage and need not hold if the model assigns that lineage another system's resources.
\end{prop}
\begin{proof}\label{loc:core-physical-6547}
Survival through $h+1$ implies survival through $h$. On each path,
$\sum_{h=0}^{H-1}\mathbf1_{\{T_{\rm fail}>h\}}=\min(T_{\rm fail},H)$, including infinite exit time. Taking expectations gives \eqref{eq:continuation-time}. A policy chosen beforehand remains available after the observation. Its prior value is the average of its conditional values, each bounded by the posterior supremum. Taking the supremum over fixed prior policies proves \eqref{eq:information-value} without assuming attainment. An arbitrary change to the predictor could reduce the estimated survival probability of the sole policy from one to zero even for a report that was certain. Componentwise ordering of all the survival curves orders their truncated sums and then their suprema.
\end{proof}

Positive waste export at successive operations gives a strict physical order to those events. Neither the order nor the predicted time remaining establishes a phenomenal duration. We next state the additional assumptions needed for such an interpretation.

\section{An independently specified phenomenal bridge}\label{ext:8106}
\label{sec:anchored-bridge}

To ask whether a continuation model is associated with experience, we specify physical processes and first-person episodes separately. Fix a compatible
comparison class \(\mathscr P\) of physically realised, lineage-rooted processes
with their reaction laws, work transactions, and responses to internal and
external interventions. Let \(\mathscr E\) be a nonempty set of possible
first-person episode types. We specify episode types independently using the discriminability metric \(d_{\mathscr E}\), affective comparison
\(\preceq_{\mathscr E}\), and experienced succession
\(\triangleleft_{\mathscr E}\). These relations can be constrained by
first-person comparisons, but none is defined in terms of a physical model.
Adjoin a distinct symbol \(\bot\) for the absence of an episode. Normalise
\(\operatorname{diam}(\mathscr E)\leq1\), and set
\(d(\bot,e)=2\) for each \(e\in\mathscr E\). Thus \(\bot\) is isolated.
The map
\[
 \Phi:\mathscr P\longrightarrow\mathscr E\sqcup\{\bot\}
\]
is a primitive psychophysical assignment, not a physical state variable.
Occurrence is \(\chi(x)=\mathbf1_{\{\Phi(x)\ne\bot\}}\).

\begin{thm}[Physical axioms alone do not entail occurrence]\label{loc:core-physical-6576}
\label{thm:bridge-independence}
Let \(T_{\rm phys}\) be any consistent set of physical axioms written
without the phenomenal sort or occurrence predicate, with a nonempty
physical domain and a specified physical organisation predicate
\(\mathscr U\). Holding each physical realisation fixed, there are expansions making $\chi(x)=\mathbf1_{\mathscr U}(x)$ true everywhere and expansions making it false everywhere. Thus neither the universal identity nor its negation follows from $T_{\rm phys}$ alone.

\end{thm}
\begin{proof}\label{loc:core-physical-6584}
Choose an episode type $e$. Interpret $\Phi$ as $e$ on $\mathscr U$ and as absence on its complement. Then reverse these assignments in a second expansion. Both preserve all physical sentences. Their occurrence values differ at each point, and the domain is nonempty.

\end{proof}

To compare physical implementations, fix a countable family
\(\mathcal I_k\) of compatible interventions up to horizon \(k\), including
interventions on the internal continuation register, its material support,
and the work ledger. Let \(P_x^I\) be the law of the aligned future
response readouts under \(I\), omitting the literal initial microstate
identifier and inert labels. Let \(L_x^I\) be a bounded normalised vector
of expected work, repair, revision, and waste transactions under the
same intervention. A single comparison interface specifies common
response and ledger coordinates for every \(x,y\in\mathscr P\). When
different substrates are compared, its interface mappings must be
specified before applying any theorem. Define on this class
\begin{equation}
 d_{\rm int}(x,y)=
 \sum_{k\ge1}2^{-k}\min\!\left\{1,\
 \sup_{I\in\mathcal I_k}
 \bigl[\operatorname{TV}(P_x^I,P_y^I)
       +\|L_x^I-L_y^I\|_1\bigr]\right\}.
 \label{eq:intervention-metric}
\end{equation}
Use a null comparison when an intervention family is empty. The total variation and norm terms obey the triangle inequality. Taking a supremum preserves it, and $\min(1,a+b)\le\min(1,a)+\min(1,b)$ for nonnegative $a,b$. The weighted sum converges, is bounded by one and satisfies the same inequality. It is zero precisely when all compared response laws and ledger expectations agree. Applying the triangle inequality in both directions shows that the induced distance is well defined on the quotient and is a metric there.

Including the outward tests makes this comparison at least as discriminating as those tests. An internal perturbation can distinguish two systems with the same outward behaviour. Conversely, a fixed cost of one and a cost that is equally likely to be zero or two have the same expectation. Without a response recording their fluctuations, this difference need not be visible. Cross-substrate comparisons require a common intervention interface.

The physical predicate $\mathscr U\subseteq\mathscr P$ of Sections~\ref{sec:emergence} and~\ref{sec:physical-model-criterion} requires an endogenously maintained, powered, constraint-revising lineage that
satisfies every physical readout, update, own-sensor, and causal-use clause
of Definition~\ref{def:physical-self-model} for a unified, ongoing model of
its own continuations. The definition of \(\mathscr U\) uses only physical
reactions, interventions, and ledger quantities, never \(\Phi\). We require
\(\mathscr U\) to be saturated under zero \(d_{\rm int}\) distance. Thus
physically indistinguishable states in this intervention signature
receive the same physical classification. If the signature is too
coarse for this, it must be enriched before applying the bridge theorem.

\begin{assumption}[Anchored stability bridge]\label{loc:core-physical-6622}
\label{ass:anchored-stability}
There are anchor sets \(A_+,A_-\subseteq\mathscr P\) identified
independently by positive and negative first-person evidence, not by
testing membership in \(\mathscr U\). The bridge asserts the further
physical agreement \(A_+\subseteq\mathscr U\) and
\(A_-\subseteq\mathscr P\setminus\mathscr U\), with
\(\chi=1\) on \(A_+\) and \(\chi=0\) on \(A_-\).
On each of the two physical regions \(\mathscr U\) and
\(\mathscr P\setminus\mathscr U\), occurrence \(\chi\) is continuous in
\(d_{\rm int}\) and invariant under zero-distance physical equivalence.
The size of a neighbourhood on which the value is constant may depend on the point. The assumption permits a change of value at the boundary between regions.

\end{assumption}

This law rules out changes of occurrence invisible at every compared scale inside a region. It leaves open whether the required anchors and regularity can be established empirically.

\begin{thm}[Propagation from anchors and the limits of identification]\label{loc:core-physical-6639}
\label{thm:anchored-propagation}
Suppose Assumption~\ref{ass:anchored-stability} holds. If every path-connected component of
\(\mathscr U\) contains a member of \(A_+\), and every path-connected
component of \(\mathscr P\setminus\mathscr U\) contains a member of \(A_-\),
then
\begin{equation}
 \Phi(x)\ne\bot\quad\Longleftrightarrow\quad x\in\mathscr U
 \qquad(x\in\mathscr P).
 \label{eq:anchored-identity}
\end{equation}
If \(\mathscr U\) is locally path-connected and has a path component
\(C\) containing no positive anchor, then the anchored-stability axioms
alone permit both an occurrence assignment that is zero on \(C\) and one
that is one on \(C\), with all physical trajectories and all existing
anchors identical. This freedom concerns an unanchored component under the stated local path-connectedness assumption.

\end{thm}
\begin{proof}\label{loc:core-physical-6657}
Because \(\bot\) is isolated, the occurrence map takes values in the
discrete space \(\{0,1\}\). A continuous map from a path-connected space
to a discrete space is constant. On each component of \(\mathscr U\), its
positive anchor fixes this constant at one. On each component of the
complement, its negative anchor fixes it at zero. This proves
\eqref{eq:anchored-identity}. For the converse, in a locally path-connected region each point has a relatively open path-connected neighbourhood within its path component. Every path component is open and its complement is a union of other open components. Thus $C$ is also closed within $\mathscr U$. Holding $\chi$ fixed elsewhere and setting it constantly to either zero or one on \(C\)
preserves continuity and every anchor value. The physical signature
\eqref{eq:intervention-metric} is unchanged.
\end{proof}

Without local path-connectedness, continuity may determine the value on an unanchored component. In $\{0\}\cup\{1/n:n\ge1\}$ with all nonzero points positive anchors, the unanchored singleton at zero must also be positive by continuity. Conversely, on the noncompact set $\{n,n+1/(n+1):n\ge1\}$ the two points in each pair can have opposite values continuously yet become arbitrarily close. Uniform control of the permitted changes requires more than continuity at each point. The topological argument gives neither an independent negative anchor nor a path between physically dissimilar systems.

\begin{cor}[Gradual cross-substrate realisation]\label{loc:core-physical-6670}
\label{cor:gradual-substrate}
If a conscious biological anchor \(x_0\in A_+\) and an artificial
realisation \(x_1\in\mathscr U\) are endpoints of a \(d_{\rm int}\)-continuous
path entirely inside \(\mathscr U\), then Assumption~\ref{ass:anchored-stability} entails \(\Phi(x_1)\ne\bot\). The path may
represent gradual replacement of material components while preserving
the funded, causally active self-model. One must establish separately that such a path exists and can be realised physically.
\end{cor}
\begin{proof}\label{loc:core-physical-6680}
The image of the path is connected and contains \(x_0\). Continuity of
\(\chi\) on \(\mathscr U\) makes \(\chi\) constant on that image, so
\(\chi(x_1)=\chi(x_0)=1\).
\end{proof}

\subsection{Content, affect, and experienced time}\label{ext:8268}

For a fixed finite action and event interface, let
\(\widehat Q_x^a(B)\) be the \emph{physically generated model law}
of the connected lineage's full future trajectories, including failure
events and represented causal-source variables, under represented action
sequence \(a\), as in Definition~\ref{def:physical-self-model}. It may be mistaken. The true law \(Q_x^a\)
is an accuracy target, not a substitute for what the lineage
represents. Define the represented continuation-distance
\begin{equation}
 d_{\widehat Q}(x,y)=
 \sup_{a,B}|\widehat Q_x^a(B)-\widehat Q_y^a(B)|.
 \label{eq:bridge-content-distance}
\end{equation}
It is a pseudometric. It retains represented failure causes and joint
sensory, material, social-event, and causal-source distinctions rather than
only a scalar survival probability. Let \(F_0:A_+\to\mathscr E\) be a
calibration map chosen from independent first-person comparisons of the
anchors. The phenomenal relations alone need not select a unique such map.
The affect clauses below apply to the model subclass whose physical
readout actually represents the declared causal-source variables. The
basic self-model criterion alone does not require every such variable.

\begin{thm}[Unique structural continuation from dense calibration]\label{loc:core-physical-6710}
\label{thm:phenomenal-extension}
Suppose \((\mathscr E,d_{\mathscr E})\) is a complete metric space, \(A_+\) is dense in
\((\mathscr U,d_{\widehat Q})\), and \(F_0\) is uniformly continuous. Then \(F_0\)
has a unique continuous extension
\(F:\mathscr U\to\mathscr E\).
If a continuous strictly increasing \(f\) satisfies
\[
 d_{\mathscr E}(F_0(x),F_0(y))=f(d_{\widehat Q}(x,y))
 \quad\text{for all }x,y\in A_+,
\]
the same equality holds for all \(x,y\in\mathscr U\). If the actual
primitive assignment \(\Phi|_{\mathscr U}\) is continuous for \(d_{\widehat Q}\) into the extended episode space and agrees with
\(F_0\), it equals \(F\) everywhere on \(\mathscr U\). Without this final
psychophysical premise, the mathematical extension is a candidate map,
not proof that its values are felt.
\end{thm}
\begin{proof}\label{loc:core-physical-6727}
For \(x\in\mathscr U\), choose \(x_n\in A_+\) with
\(d_{\widehat Q}(x_n,x)\to0\).
Uniform continuity makes \(F_0(x_n)\) Cauchy. Completeness supplies a
limit \(F(x)\). Interleaving two approximating sequences shows the limit
does not depend on the sequence. A constant sequence verifies extension on $A_+$. Given $\varepsilon>0$, choose a common source tolerance $\delta>0$ for output tolerance $\varepsilon/2$. For points at distance less than $\delta/3$, sufficiently late approximating anchors are within $\delta$ of each other. Passing to limits bounds their image distance by $\varepsilon/2<\varepsilon$. Thus the extension is uniformly continuous. The stated distance equality passes to limits by continuity of both distance functions and $f$. Two continuous maps agreeing on a dense subset agree
everywhere, giving the last assertion.
\end{proof}

This representation determines relations between contents up to the chosen phenomenal anchors and their symmetries. The physical calculation alone does not identify an intrinsic quality. Continuity of the actual
\(\Phi\) in \(d_{\widehat Q}\) is a new psychophysical premise,
independent of the occurrence-stability premise in
\(d_{\rm int}\). In a finite model class the represented-law
pseudometric may induce a discrete quotient, in which case density of
anchors requires calibration of every predictive class and the
extension theorem adds little. It is substantive for a continuous
family with independently anchored states dense in that metric.

\subsubsection{Typed calibration and partial identification of experience}
\label{sec:typed-calibration}

The final uniqueness conclusion in Theorem~\ref{thm:phenomenal-extension} uses a stronger premise than a bridge for represented content alone.
The pseudometric \(d_{\widehat Q}\) records differences between physically
represented future laws. The primitive episode type \(\Phi(x)\) was
allowed to carry content, affect, and temporal character. If two
implementations have the same represented laws but different completed
model-evaluation measures \(\nu_M\), then \(d_{\widehat Q}=0\), while a
positive temporal bridge as in Proposition~\ref{prop:temporal-bridge} may distinguish their experienced durations.
Thus continuity of the \emph{whole} assignment \(\Phi\) in
\(d_{\widehat Q}\) is an additional sufficiency axiom. It cannot be
deduced from occurrence stability in \(d_{\rm int}\), from the physical
self-model criterion, or from that temporal bridge. We therefore apply the content conclusion to an independently specified observable of phenomenal content.

Let \(X\subseteq\mathscr U\) be a comparison class on which the separate
occurrence bridge has established \(\chi=1\). Let
\(\pi_C:\mathscr E\to(C,d_C)\) be a content observable specified by
first-person discriminations independently of \(\widehat Q\), and write
\(c(x)=\pi_C(\Phi(x))\) for \(x\in X\). It may be a partial description
of phenomenal character. It is not stipulated to encode affect or
duration. Put \(d=d_{\widehat Q}|_X\), using the fixed action and event
interface of \eqref{eq:bridge-content-distance}. Let \(A\subseteq X\)
be positive anchors with independently calibrated \(c_0:A\to C\).

\begin{assumption}[Quantitative bridge for a specified content observable]\label{loc:core-physical-6775}
\label{ass:typed-content-lipschitz}
For a nonempty calibrated set and a constant \(0\le L_C<\infty\) fixed before testing new anchor pairs,
the actual content observable obeys \(c|_A=c_0\) and
\[
 d_C(c(x),c(y))\le L_C d(x,y)\qquad(x,y\in X).
\]
This includes the substantive claim that content is constant on every
zero-\(d_{\widehat Q}\) fibre. Neither \(L_C\) nor this factorisation is
derived from the represented law itself.
\end{assumption}

\begin{thm}[Content bounds and limits of uniqueness with sparse anchors]\label{loc:core-physical-6787}
\label{thm:sparse-content-bounds}
Under Assumption~\ref{ass:typed-content-lipschitz}, every pair of
anchors satisfies
\[
 d_C(c_0(a),c_0(b))\le L_C d(a,b).
 \tag{\thesection-C1}\label{eq:typed-anchor-test}
\]
Any two \(L_C\)-Lipschitz maps \(c_1,c_2:X\to C\) agreeing with the same
anchor calibration satisfy
\[
 d_C(c_1(x),c_2(x))\le 2L_C\operatorname{dist}_d(x,A)
 \qquad(x\in X).
 \tag{\thesection-C2}\label{eq:typed-content-gap}
\]
Consequently, a dense anchor set gives at most one such map, and an
\(\eta\)-dense anchor set bounds the pointwise disagreement of any two
maps by \(2L_C\eta\). These conclusions concern uniqueness \emph{if an
actual bridge exists}. For an arbitrary metric target \(C\), pairwise
anchor consistency \eqref{eq:typed-anchor-test} does not itself ensure
that an extension exists.
\end{thm}
\begin{proof}\label{loc:core-physical-6809}
The first inequality is the assumed bridge restricted to anchors.
For every \(a\in A\), the triangle inequality and the two Lipschitz
bounds give
\[
 d_C(c_1(x),c_2(x))
 \le d_C(c_1(x),c_0(a))+d_C(c_0(a),c_2(x))
 \le 2L_Cd(x,a).
\]
Take the infimum over \(a\). Density and the uniform \(\eta\) bound
give the two consequences. The obstruction can occur already for Bernoulli predictions of a single event. Give $a,b,x$ respective probabilities $0,1,1/2$, and use total variation distance. With $C=\{0,1\}$, $L_C=1$ and calibrated values $0,1$, the anchor inequality holds with equality. Neither possible value at $x$ is within $1/2$ of both anchors.
\end{proof}

The factor two in the disagreement bound is sharp without further constraints. For a real-valued content coordinate with one anchor of value zero, a second point at distance $r$ can receive either $L_Cr$ or $-L_Cr$.

This theorem makes a finite calibration useful without claiming that
it determines an intrinsic quality. A violation of
\eqref{eq:typed-anchor-test} refutes the joint assumptions about the content metric, \(L_C\), the interface and the bridge law. The mathematics
does not decide which empirical premise failed. When \(A\) is dense
and \(C\) is complete, the extension argument of Theorem~\ref{thm:phenomenal-extension} applies to \(c_0\) and gives existence
and uniqueness for the \emph{content observable}. It still identifies
the actual observable only under Assumption~\ref{ass:typed-content-lipschitz}.

\begin{prop}[A scalar continuation time cannot determine content]\label{loc:core-physical-6835}
\label{prop:scalar-content-no-go}
There are two self-model states with equal survival curves for every
action and horizon, and therefore equal
\(\mathcal T^\ell\), but with \(d_{\widehat Q}=1\). Hence no function of the scalar
anticipated lifetime alone recovers every represented event distinction.
\end{prop}
\begin{proof}\label{loc:core-physical-6842}
Consider two constant regimes with distinct sensed bits. In each, both preparatory routes are safe and the next bit equals the present one. Keep the chosen route in the represented trajectory. A powered register takes readings from the system's own sensor, computes both joint alternatives and selects the route using its predicted bit. Clamping that readout at fixed plant state changes the actual preparation, and switching the connector between systems with different bits changes the prediction. Fund each cycle with a buffer above all intermediate debits, two supplied work units restoring one unit each for updating and routing, and a repair unit restoring the damaged integrity token. Export residual material. Both routes are compatible under this stipulated law. All survival probabilities are one and both optimised lifetimes are $H$. Yet the represented event that the next bit is zero has probability one in one state and zero in the other, giving $d_{\widehat Q}=1$ by \eqref{eq:bridge-content-distance}.

\end{proof}

The example rules out recovering every represented distinction from anticipated lifetime. It leaves open whether a particular affect coordinate might depend only on a scalar. To include the source of the event and the extent to which the system can influence it, we introduce two further coordinates.

For a controlled event \(o\), let \(x_o\) denote the physical state whose
continuation model has been updated by \(o\), and define an affect signature
\[
 A_P(x,o)=
 \bigl(\Delta\mathcal T^\ell_x(o),\
       d_{\widehat Q}(x,x_o),\
       \operatorname{source}_x(o),\
       \operatorname{controllability}_x(o)\bigr).
\]
The last two coordinates are causal properties. For a finite declared
set of source classes \(\mathcal J\), take
\(\operatorname{source}_x(o)\) to be the posterior distribution on
\(\mathcal J\) under the specified intervention model on the
comparison class where the modelled probability of \(o\) is
positive. At zero modelled probability, the signature is undefined
unless a separate physically specified convention is supplied.
Put
\[
\operatorname{controllability}_x(o)=
 \sup_{a,a'}|\widehat Q_x^a(o)-\widehat Q_x^{a'}(o)|
\]
over physically admissible actions. Equip the source distribution with
total-variation distance and the affect-signature space with the
corresponding product metric. A posterior can be discontinuous where the
conditioning event has vanishing modelled probability. A continuous calibration induces a continuous map on physical states if the complete affect signature is continuous. The following conditions suffice. With both denominators at least $m>0$ and changes at most $r$ in each joint probability and denominator, each posterior component changes by at most $2r/m$, by adding and subtracting the second numerator divided by the first denominator. Summing over the finite source classes controls total variation. On a common fixed action set, a uniform change $r$ in event probabilities changes the displayed oscillation by at most $2r$. Require continuity of the lifetime estimates and of the updated model as well as the initial one. The triangle inequality then controls the distance between the two models.

For example, the same represented Bernoulli parameter $1/2$ and the same positive report probability can yield updated parameters of $1/2$ and one, depending on an omitted bit. The shifts in total variation are zero and $1/2$ at zero initial model distance. A positive conditioning probability alone does not exclude such a rewrite.

The independently specified phenomenal
affect properties remain properties of \(\mathscr E\), rather than
definitions of the coordinates of \(A_P\).

For affect, a real-valued calibrated comparison admits an exact
existence and identification result even when anchors are sparse. Fix
an event class \(o\) and let \(Z\) be the metric space of physically
attainable affect signatures \(z=A_P(x,o)\), with the metric declared
independently of phenomenal calibration. Let \(B\subseteq Z\) be a
nonempty set of signatures of independently assessed positive anchors.
For each \(b\in B\), let \(v_0(b)\in\mathbb R\) be one independently
calibrated scalar phenomenal affect coordinate. This coordinate may
represent a valence comparison. No scalar is assumed to exhaust an
emotion. If two anchors have the same physical signature, \(v_0\)
must assign them the same value for it to be a function on \(B\).

\begin{thm}[Sharp identified interval for an affect coordinate]\label{loc:core-physical-6894}
\label{thm:affect-envelopes}
Fix \(0\le L_A<\infty\) before examining a new anchor pair. There exists
an \(L_A\)-Lipschitz map \(G:Z\to\mathbb R\) extending \(v_0\) if and
only if
\[
 |v_0(a)-v_0(b)|\le L_A d_Z(a,b)
 \qquad(a,b\in B).
 \tag{\thesection-A1}\label{eq:affect-anchor-test}
\]
When this condition holds, define
\[
 G_-(z)=\sup_{b\in B}\{v_0(b)-L_A d_Z(z,b)\},\qquad
 G_+(z)=\inf_{b\in B}\{v_0(b)+L_A d_Z(z,b)\}.
 \tag{\thesection-A2}\label{eq:affect-envelopes}
\]
Both are finite \(L_A\)-Lipschitz extensions of \(v_0\), and
\(G_-\le G_+\). For each \(z\), the values attained there by all
\(L_A\)-Lipschitz extensions are exactly the closed interval
\([G_-(z),G_+(z)]\). Moreover,
\[
 0\le G_+(z)-G_-(z)
 \le 2L_A\operatorname{dist}_{d_Z}(z,B).
 \tag{\thesection-A3}\label{eq:affect-envelope-width}
\]
Thus the calibrated bridge is unique exactly when \(G_-=G_+\) on
\(Z\). It is unique on \(\overline B\), but generally remains
underdetermined away from it.
\end{thm}
\begin{proof}\label{loc:core-physical-6923}
Restriction of an extension gives necessity of \eqref{eq:affect-anchor-test}.
Assume that inequality. For \(a,b\in B\), the triangle inequality gives
\[
 v_0(a)-L_A d_Z(z,a)
 \le v_0(b)+L_A d_Z(a,b)-L_A d_Z(z,a)
 \le v_0(b)+L_A d_Z(z,b).
\]
Taking the supremum and infimum proves \(G_-\le G_+\).
Choosing one fixed anchor and applying the anchor Lipschitz bound
shows that both envelopes are finite at every \(z\). A supremum or
infimum of functions with common Lipschitz constant \(L_A\) is
\(L_A\)-Lipschitz when finite. At an anchor \(a\), the term indexed by
\(a\) and \eqref{eq:affect-anchor-test} give
\(G_-(a)=G_+(a)=v_0(a)\). Any other \(L_A\)-Lipschitz extension
\(G\) is bounded by the two envelopes, since for each \(b\)
\(v_0(b)-L_A d_Z(z,b)\le G(z)\le
v_0(b)+L_A d_Z(z,b)\). Conversely, every value between the two
envelopes at a fixed \(z\) is attained there by a convex combination
\((1-\lambda)G_-+\lambda G_+\), which is another
\(L_A\)-Lipschitz extension. Finally, for every \(b\in B\),
\(G_-(z)\ge v_0(b)-L_A d_Z(z,b)\) and
\(G_+(z)\le v_0(b)+L_A d_Z(z,b)\). Take the infimum over \(b\)
to obtain \eqref{eq:affect-envelope-width}.
\end{proof}

The existence of a mathematical \(G\) is not evidence that the actual
phenomenal affect equals \(G(A_P(x,o))\). That equality, and a
predeclared finite \(L_A\), are the separate psychophysical bridge
premises. Once they are assumed, \eqref{eq:affect-envelopes} gives
sharp, falsifiable bounds at every physically measured signature. A
zero-width interval determines this one affect coordinate within the
assumed class, not the whole felt emotion.

\begin{prop}[Affect calibration extends only with its bridge law]\label{loc:core-physical-6957}
\label{prop:affect-extension}
Fix a controlled event class \(o\). Let \(A_P(\,\cdot\,,o)\) be
continuous in \(d_{\widehat Q}\), let
\(A_{\mathscr E}:\mathscr E\to Y\) be an independently specified
continuous map into a metric space of phenomenal affect comparisons,
and let \(G\) be a continuous map from the physical affect-signature
space to \(Y\). Under Theorem~\ref{thm:phenomenal-extension}, assume
additionally that the actual \(\Phi|_{\mathscr U}\) is continuous in
\(d_{\widehat Q}\) and agrees with \(F_0\) on \(A_+\). If
\[
 A_{\mathscr E}(F_0(x))=G(A_P(x,o))
 \qquad\text{for every }x\in A_+,
\]
then the same relation holds for every \(x\in\mathscr U\), with
\(F(x)=\Phi(x)\). Without the additional premise the proposition
constrains only the candidate extension \(F\), not actual felt affect.
The result does not determine \(G\). The anchor relation and continuity
are substantive psychophysical premises.
\end{prop}
\begin{proof}\label{loc:core-physical-6977}
For \(x\in\mathscr U\), take anchor states \(x_n\to x\) in
\(d_{\widehat Q}\). Theorem~\ref{thm:phenomenal-extension} gives
\(F_0(x_n)\to F(x)=\Phi(x)\). Continuity of \(A_{\mathscr E}\), \(G\), and
\(A_P\) carries the displayed equality to the limit.
\end{proof}

These constraints on felt valence and emotion depend on the
calibrated affect map. Explaining grief, fear or pleasure from
expected lifetime alone would require a further relation between
that scalar and the independently assessed affective states.

Let an ongoing model process have a locally finite positive measure
\(\nu_M\) of physically completed, work-paid self-model evaluation cycles.
It may be atomic for discrete cycles or absolutely continuous when
summarised by a locally integrable rate \(r_M(t)\), and it includes
completed maintenance evaluations even when the predicted law is unchanged.
Its intrinsic update clock is
\begin{equation}
 \theta_\gamma(t_0,t_1)=\nu_M((t_0,t_1]),
 \qquad \nu_M(dt)=r_M(t)\,dt\ \text{in the rate case}.
 \label{eq:bridge-clock}
\end{equation}
This physical clock is not stipulated to equal felt duration. Let
\(D_{\mathscr E}(\gamma;t_0,t_1)\in\mathbb R_{\ge0}\) be an independently specified additive numerical duration functional on first-person
episodes in a calibrated class.

\begin{prop}[Temporal calibration on a specified clock class]\label{loc:core-physical-7004}
\label{prop:temporal-bridge}
Let \(I=[t_0,t_1]\) be a calibrated interval for a continuing lineage with an active model. Let \(\nu_M\) be a finite positive measure on \(I\), with
\(m=\nu_M((t_0,t_1])>0\). For every subinterval \([s,t]\subseteq I\), put
\(\theta(s,t)=\nu_M((s,t])\). Suppose an independently assessed
phenomenal duration \(D(s,t)\) is additive over adjacent subintervals,
and the proposed bridge asserts \(D(s,t)=g(\theta(s,t))\) for one
nondecreasing function \(g\) with \(g(0)=0\) on all attainable clock
increments in this class. Assume either (i) $\nu_M$ is nonatomic, or (ii) $\nu_M|_{(t_0,t_1]}=h\sum_{j=1}^n\delta_{s_j}$ consists of equal atoms of mass $h>0$ at times $t_0<s_1<\cdots<s_n\le t_1$ and the successive single-cycle intervals lie in the same additive calibrated class. Then there is
a \(k\ge0\) such that
\[
 D(s,t)=k\theta(s,t)\qquad([s,t]\subseteq I).
\]
One independently calibrated subinterval with both
\(\theta(s,t)>0\) and \(D(s,t)>0\) makes \(k>0\).
Neither case establishes phenomenal succession from the
physical order of cycles. That remains a separate order-preservation
law.
\end{prop}
\begin{proof}\label{loc:core-physical-7024}
In case (i), the cumulative function
\(F(t)=\nu_M((t_0,t])\) is continuous and runs from \(0\) to \(m\).
For any \(u,v\ge0\) with \(u+v\le m\), choose ordered cut points
whose cumulative values are \(0,u,u+v\). Additivity of \(D\) and
$\theta$ gives $g(u+v)=g(u)+g(v)$. Hence $g(jm/n)=jg(m)/n$ for $0\le j\le n$ by repeated addition. For each $x\in[0,m]$ take $j=\lfloor nx/m\rfloor$. Monotonicity gives $g(x)\ge xg(m)/m-g(m)/n$. Let $n$ grow and apply the same bound to $m-x$ to get the reverse inequality by additivity. Thus $k=g(m)/m\ge0$. This proof needs no separate continuity of $g$.

In case (ii), additivity over the successive one-cycle intervals
gives \(g(jh)=jg(h)\) for \(j=0,\ldots,n\), so
\(k=g(h)/h\). The argument says nothing about a different clock
class without a shared \(g\) or an independently justified transport
law.
\end{proof}
A positive duration for a positive increment implies $k>0$ in either case. For unequal successive masses one and two, the monotone values $g(0),g(1),g(2),g(3)=0,1,3,4$ satisfy additivity at every cut between adjacent intervals but violate proportionality. Even one atom of mass two together with diffuse mass one allows duration equal to diffuse mass plus three when the atom is included, represented by $g(x)=x+\min(1,\max(0,x-1))$.

The proportionality is testable within a calibrated class. Different
classes may have different \(k\) unless a further invariance principle
relates them, and no part of the proof derives the bridge law
\(D_{\mathscr E}=g(\theta_\gamma)\) from reaction dynamics.

Occurrence, content, affect and duration use different calibration data. A successful test of one relation leaves the others to be assessed independently.

\subsection{Causal transport beyond continuous replacement paths}\label{ext:8651}
\label{sec:causal-transport}

The anchored-stability bridge propagates occurrence along continuous paths
inside a physical region. An artificial implementation may be causally
matched to a biological one while no such path exists in the declared
intervention metric. Distinct gate configurations and chemical identities can lie in separate path components. The following proposed law adds a precise transfer
relation. It is a substantive psychophysical principle, not a consequence
of reaction dynamics or of the word ``model.''

\begin{definition}[Time-preserving physical intervention conjugacy]\label{loc:core-physical-7057}
\label{def:bridge-conjugacy}
Fix a common mesoscopic state and intervention interface for the comparison class. Retain the physical self-model, work, revision and lineage variables. The pointed processes
\(x,y\in\mathscr P\) have an intervention conjugacy
\(\psi:x\rightsquigarrow y\) when there are specified measurably invertible bijections
between their reachable on-board material
states, action paths, diagnostic interventions, internal update and
counterfactual readout operations, and recorded reaction events, such
that the following identities hold for every finite intervention word \(I\),
time horizon \(t\), and event \(B\).
\[
 P_y^{\psi I}(\psi B;t)=P_x^I(B;t),\qquad
 L_y^{\psi I}(t)=\psi_L L_x^I(t).
\]
The map \(\psi_L\) preserves the numerical available-work, repair,
revision, model-operation, and waste transactions after a fixed unit
conversion. It also maps required material ancestry edges of the focal
lineage and the effects of selective interventions on its own-state
connector and continuation register. The physical correspondences and
their coarse-graining maps on this common interface must be fixed
before consulting the
phenomenal classification and then checked against physically
realisable interventions. A mathematical decoder of outward behaviour alone cannot establish these correspondences. For transport within each region, we use only
conjugacies that preserve the
intervention-tested predicate \(\mathscr U\), as the mapped readout,
update, own-connector, causal-use, work, revision, and lineage clauses must all hold for the corresponding process. This mesoscopic match does not assert
microscopic identity. The covariance law below is substantive partly
because it treats the declared resolution as psychophysically complete.
Conjugacies compose and invert on that common interface, giving a
groupoid \(\mathscr G\) on its physically comparable processes. If
different resolutions are needed, an arrow is instead typed by its
chosen interface and composes only with an arrow using the same
intermediate interface.
\end{definition}

The definition is deliberately stronger than policy equivalence. A
reflex that happens to choose the same actions as a self-model lacks a
mapped joint counterfactual readout and selective register intervention.
It therefore supplies no arrow of \(\mathscr G\) by relabelling its action
table. An implementation with those actual operations may supply an
arrow even if its circuits are arranged as tables.

\begin{assumption}[Causal transport of occurrence]\label{loc:core-physical-7103}
\label{ass:causal-transport}
For every verified intervention conjugacy \(\psi:x\rightsquigarrow y\),
the independently specified phenomenal occurrence assignment obeys
\(\chi(y)=\chi(x)\). In addition, occurrence obeys the within-region
continuity clause of Assumption~\ref{ass:anchored-stability}. This is a
substrate-general psychophysical covariance law over \emph{implemented}
causal organisation. It is not the definition of \(\mathscr U\).
\end{assumption}

First quotient \(\mathscr P\) by zero \(d_{\rm int}\) distance. The
physical predicate \(\mathscr U\) and occurrence \(\chi\) descend to
this metric quotient by their stated saturation premises. Let
\(\sim_{\rm tr}\) be the smallest equivalence relation on the quotient
generated by (i) pairs in the same path-connected component of
\(\mathscr U\) or of its complement and (ii) images of arrows of
\(\mathscr G\). Every transport class lies entirely within one of
these two physical regions. Its occurrence conclusion lifts to the
original process class.

\begin{thm}[Exact anchor coverage under causal transport]\label{loc:core-physical-7123}
\label{thm:transport-coverage}
Assume the independent anchor membership and values of Assumption~\ref{ass:anchored-stability}, plus Assumption~\ref{ass:causal-transport}. If every \(\sim_{\rm tr}\) class inside
\(\mathscr U\) meets \(A_+\), and every such class outside
\(\mathscr U\) meets \(A_-\), then
\[
 \chi(x)=\mathbf1_{\mathscr U}(x)\qquad(x\in\mathscr P).
\]
Here anchors and physical regions are understood through their images
in the metric quotient. This coverage can hold even when the path-only
coverage of Theorem~\ref{thm:anchored-propagation} fails. Conversely,
if each physical region of the quotient is locally path-connected and
a transport class contains no
anchor of its region, the occurrence premises alone leave that entire
class free to take either value while preserving all existing anchor
values and physical trajectories.
\end{thm}
\begin{proof}\label{loc:core-physical-7142}
By continuity into the discrete space \(\{0,1\}\), \(\chi\) is
constant on each path component in a physical region. By causal
transport it is constant across every conjugacy arrow. It is therefore
constant on each class generated by these relations. An anchor fixes
that constant. For the converse, path components are open in a locally
path-connected region, and transport classes are unions of such open
components. Each class and its complement are thus open relative to
that region. Flipping \(\chi\) on one unanchored class preserves
within-region continuity, invariance across arrows, and all anchors.
It changes no physical process or transition law.
\end{proof}

\begin{prop}[Strict extension of path-only propagation]\label{loc:core-physical-7155}
\label{prop:transport-strict}
The two laws have different implications on the following comparison space. Take a funded $\mathscr U$ witness with a distinguishable raw sensor code that influences its operation and an implementable copy under a permutation of this code. Take the resulting discrete
two-point \(\mathscr U=\{x,y\}\) with positive anchor
\(A_+=\{x\}\), and a verified intervention conjugacy
\(\psi:x\rightsquigarrow y\) that permutes recorded sensor labels.
For example, include a no-operation diagnostic of the active routing
coupler in every $\mathcal I_k$. Its causally used raw sensor code is
deterministically \(0\) at \(x\) and \(1\) at \(y\), while \(\psi\)
swaps these codes throughout the model-update circuit and leaves all
physical work transactions matched. The fixed
comparison interface used by \(d_{\rm int}\) retains raw labels, so
the total-variation distance between their response laws is one at every horizon and
\(d_{\rm int}(x,y)=1\), although their kernels commute after
\(\psi\). Both \(\chi(y)=0\) and
\(\chi(y)=1\)
are continuous and agree with the anchor. Assumption~\ref{ass:causal-transport} forces \(\chi(y)=1\).
\end{prop}
\begin{proof}\label{loc:core-physical-7174}
In a discrete space the singletons are different path components and
every binary function is continuous. The conjugacy relates the two points under
\(\sim_{\rm tr}\), so the two occurrence values agree.
If the comparison first aligns and erases the raw code difference, this example no longer proves strictness for that interface.
\end{proof}

\begin{cor}[Robust transfer across a finite chain]\label{loc:core-physical-7181}
\label{cor:bridge-robust-chain}
Under the continuity clause of Assumption~\ref{ass:anchored-stability}, let \(K\subseteq\mathscr U\) be compact
in the intervention metric quotient. There is a \(\delta_K>0\) such
that any two points of \(K\) with \(d_{\rm int}(x,y)<\delta_K\) have
the same occurrence value. Hence a finite chain in \(K\), with every
successive distance below \(\delta_K\), transports a positive anchor
to its endpoint even when no continuous replacement path exists.
The physical theory alone gives no numerical lower bound on
\(\delta_K\). A chain certified only by outward behaviour does not
establish the premise.
\end{cor}
\begin{proof}\label{loc:core-physical-7194}
A continuous map from the compact metric quotient \(K\) into the
discrete space \(\{0,1\}\) is uniformly continuous. Choose
\(\delta_K\) for output tolerance \(1/2\). Since distinct output
values differ by one, each sufficiently close pair has equal output.
Apply this equality successively along the chain.
\end{proof}

To transport phenomenal \emph{character}, a conjugacy must specify
how physical event labels correspond. A proposed stronger bridge assigns
each arrow \(\psi\) a phenomenal isometry
\(\rho_\psi:\mathscr E\to\mathscr E\) preserving first-person
discriminability, affective comparison, and succession. The assignments
obey \(\rho_{\mathrm{id}}=\mathrm{id}\) and
\(\rho_{\varphi\circ\psi}=\rho_\varphi\circ\rho_\psi\). For a label-preserving conjugacy, the proposed rule is \(\rho_\psi=\mathrm{id}\).
For one that permutes sensory channels, \(\rho_\psi\) must be
constrained by independent first-person anchor comparisons where those
exist, rather than guessed from physical labels. If no such calibration
exists, its qualitative action remains an additional free premise. The
\emph{content-transport law} is the further psychophysical premise
\[
 \Phi(y)=\rho_\psi\Phi(x)\quad\text{for each arrow }
 \psi:x\rightsquigarrow y\text{ with }\Phi(x)\ne\bot.
\]
It is not entailed by the occurrence law. Two processes may both have
an episode while the assignment of qualitative character remains
different.

\begin{prop}[Compatibility of content extension and transport]\label{loc:core-physical-7223}
\label{prop:transport-content-compatibility}
Suppose the dense-anchor premises of Theorem~\ref{thm:phenomenal-extension} hold and the actual assignment
\(\Phi|_{\mathscr U}\) is continuous in \(d_{\widehat Q}\) and agrees
with \(F_0\), so \(\Phi=F\) on \(\mathscr U\). For a conjugacy arrow
\(\psi:x\rightsquigarrow y\) inside \(\mathscr U\), the content
transport law is compatible with that extension exactly when
\[
 F(y)=\rho_\psi F(x).
\]
In particular, if \(d_{\widehat Q}(x,y)=0\), then compatibility
requires \(\rho_\psi F(x)=F(x)\). A loop-consistent choice of
\(\rho_\psi\) can still violate this pairwise condition, so both
checks are required when the two bridge clauses are applied together.
\end{prop}
\begin{proof}\label{loc:core-physical-7239}
The first condition is the content-transport equation after
substitution of \(\Phi=F\). Continuity of \(F\) on the represented-law
pseudometric identifies any two zero-distance states, giving
\(F(y)=F(x)\) and the displayed fixed-point requirement.
\end{proof}

\begin{prop}[Loop consistency of content transport]\label{loc:core-physical-7246}
\label{prop:transport-loop}
Let \(x\) be a positive anchor with independently specified episode
\(e=\Phi(x)\). If a composable sequence of intervention conjugacies
starts and ends at \(x\), then content transport is consistent only if
the corresponding composite phenomenal isometry fixes \(e\). In
particular, a proposed calibration with \(\rho_{\rm loop}e\ne e\)
refutes that set of physical correspondences and bridge assignments.
\end{prop}
\begin{proof}\label{loc:core-physical-7255}
Successive content-transport equations imply
\(\Phi(x)=\rho_{\rm loop}\Phi(x)\). Substituting \(\Phi(x)=e\)
gives the claimed fixed-point condition.
Loop consistency alone need not ensure compatibility with a calibrated extension. Give two points different calibrated contents and use identity transport on the only connecting arrow and its inverse. Each loop fixes both values, yet the direct arrow fails its required content equality.
\end{proof}

The content law can compare disconnected implementations directly. An anchor and calibrated isometries determine content along a chain of conjugacies, subject to the compatibility checks above. A path segment carrying only occurrence supplies no corresponding content equation. Without content anchors or calibrated label actions the assignment can remain underdetermined, though loop constraints or continuity from a dense calibration may still restrict it. A match between physical graphs alone cannot specify the intrinsic episode \(e\).

\subsubsection{Anchored transfer with an independently specified boundary}
\label{sec:finite-resolution-bridge}

The preceding occurrence theorems use continuity separately on
\(\mathscr U\) and on its complement. That law singles out the proposed
physical boundary as a possible discontinuity of experience. A more
independent and testable version specifies physical comparison domains
\emph{before} applying the life/model predicate or consulting
phenomenal labels. It establishes the proposed identity only where coverage has been verified.

Let \(d_*=d_{\rm int}\) be the declared intervention pseudometric on
\(\mathscr P\). A \emph{comparison chart} \(R\subseteq\mathscr P\) is
a physically predeclared class with a common aligned intervention
interface and stable measurement protocol. The chart is fixed without
using \(\Phi\), the anchor labels, or membership in \(\mathscr U\).
Let \(\mathcal R\) be a declared family of such charts. It need not
partition \(\mathscr P\), and its adequacy for a proposed physical
transition must be checked rather than inferred from the theorem.
For each chart, fix a nondecreasing modulus
\(\omega_R:[0,1]\to[0,2]\), continuous at zero with
\(\omega_R(0)=0\), before testing target anchor pairs. A modulus may
be calibrated on separate first-person comparisons, but it may not be
chosen after seeing a conflicting held-out pair.

For this finite-resolution test, fix a separate family
\(\mathscr G_0\) of verified intervention conjugacies at the
declared comparison interfaces. Specify and verify the maps
using the physical operations, response laws and ledger records
at those interfaces, independently of \(\chi\), the anchors and
membership in \(\mathscr U\). Reserve \(\mathscr G\)
for regionwise transport. In \(\mathscr G_0\) admit every map
passing the predeclared physical tests. Where the
interface already preserves every defining test of \(\mathscr U\),
membership agreement follows automatically. Otherwise it must be
checked for the proposed occurrence identity.

At the current resolution, \(d_{\rm int}=0\) matches response laws
and \emph{expected} ledger vectors. It need not match the joint law
of transaction fluctuations or the timing of completed model cycles.
Applying a psychophysical zero-distance rule to that interface asserts
that the omitted distinctions do not matter to the compared phenomenal
observable. If this assumption lacks justification, the response signature must be
enriched with the relevant joint ledger and cycle records before the
law below is proposed. That enrichment must be fixed before testing
the target anchors.

\begin{assumption}[Quantitative, boundary-independent occurrence bridge]\label{loc:core-physical-7306}
\label{ass:finite-resolution-bridge}
For every \(R\in\mathcal R\) and \(x,y\in R\), the independently
specified occurrence assignment satisfies
\begin{equation}
 2|\chi(x)-\chi(y)|
 \le \omega_R\bigl(d_*(x,y)\bigr).
 \label{eq:finite-resolution-law}
\end{equation}
For each verified \(\psi:x\rightsquigarrow y\) in \(\mathscr G_0\),
it also satisfies \(\chi(x)=\chi(y)\). Neither clause mentions
\(\mathscr U\). Both are proposed psychophysical laws, not consequences
of intervention equivalence or reaction dynamics.
\end{assumption}

Build an undirected \emph{bridge graph} on \(\mathscr P\). Put an edge
between \(x,y\) if they belong to one chart \(R\) and
\(\omega_R(d_*(x,y))<2\), or if a verified conjugacy in
\(\mathscr G_0\) links them. Write \([x]_{\rm br}\) for its finite-chain
connected component. Let \(W_+\) be the union of components meeting
an independently assessed positive anchor \(A_+\), and \(W_-\)
the union of components meeting an independently assessed negative
anchor \(A_-\). These sets are constructed from physical comparisons,
the predeclared modulus, and independently assessed anchor labels.
They do not use \(\mathscr U\).

\begin{thm}[Finite-resolution anchor propagation and its limit]\label{loc:core-physical-7332}
\label{thm:finite-resolution-propagation}
Under Assumption~\ref{ass:finite-resolution-bridge} and the independently
assessed anchor values \(\chi|_{A_+}=1\), \(\chi|_{A_-}=0\), the following conclusions hold.
\begin{enumerate}
\item Occurrence is constant on every bridge-graph component. Hence
\(\chi=1\) on \(W_+\), \(\chi=0\) on \(W_-\), and
\(W_+\cap W_-\ne\varnothing\) refutes the conjunction of the proposed laws and anchor assignments.
\item If the physical predicate \(\mathscr U\) is a union of bridge
components, every component inside \(\mathscr U\) meets \(A_+\), and
every component outside it meets \(A_-\), then
\(\chi=\mathbf1_{\mathscr U}\) on \(\mathscr P\). Without negative-anchor
coverage the first, positive implication still holds on
\(W_+\cap\mathscr U\), but absence of experience outside
\(\mathscr U\) has not been derived.
\item A necessary physical compatibility condition for the proposed
identity under this bridge is that \(\mathscr U\) be a union of bridge
components. In particular, if a predeclared chart contains
\(x\in\mathscr U\) and \(y\notin\mathscr U\) with
\(\omega_R(d_*(x,y))<2\), the quantitative bridge and the proposed
identity cannot both hold.
\end{enumerate}
At the binary level an assignment satisfying the bridge and anchors exists if and only if no component contains opposite anchor labels. When consistent, the assignment is unique precisely when each component contains an anchor.

\end{thm}
\begin{proof}\label{loc:core-physical-7358}
On a chart edge, \eqref{eq:finite-resolution-law} gives
\(2|\chi(x)-\chi(y)|<2\), so the binary values agree. On a conjugacy
edge they agree by the second bridge clause. Induction along a finite
chain proves constancy and item 1. The coverage assumptions then fix
the constant on each component to the prescribed value of the
physical predicate, proving item 2. If \(\chi=\mathbf1_{\mathscr U}\)
but \(\mathscr U\) changes within a bridge component, the component
would have both occurrence values, contradicting item 1. This proves
item 3. Conversely, assign one to the components containing positive anchors and zero to all others when there is no conflict. Each comparison between different components has bound two, and each required conjugacy stays inside a component, so the assignment is valid. Every uncovered component can be flipped independently. For instance, take two points $a,y$ in $\mathscr U$ with $d_*(a,y)=1$, one chart $R=\{a,y\}$, no
conjugacy between the two points, \(\omega_R(t)=2t\), and \(A_+=\{a\}\). The graph has two
components. Both assignments \((\chi(a),\chi(y))=(1,1)\) and
\((1,0)\) satisfy the same anchor and bridge law. Thus an unanchored
component cannot generally be classified without additional evidence
or a stronger psychophysical premise.
\end{proof}

This gives a prediction at a specified finite resolution. For example, a predeclared
linear law \(\omega_R(t)=\min\{2,L_Rt\}\), with \(L_R>0\), transfers occurrence
along every chart comparison with \(d_*(x,y)<2/L_R\), as well as
along verified conjugacies. Opposite independently assessed anchors
joined by such comparisons falsify the law even when the path-only
theorem has no continuous replacement path. A chart that crosses
\(\mathscr U\) at subthreshold distance exposes a conflict between
the proposed physical boundary and this independent regularity law.
A chart refined in response to such a conflict would require an independent test.

The graph law concerns occurrence. It does not say that the physical
continuation law produces a quale, an emotion, or a subjective clock.
The typed content, affect, and duration bridges remain additional
premises. Where the components containing positive anchors support a content
observable \(c=\pi_C\circ\Phi\), they can nevertheless be combined
with the same finite-chain method while keeping the observables distinct.

\begin{prop}[Typed content bound along a calibrated chain]\label{loc:core-physical-7393}
\label{prop:typed-content-chain}
Let \(x_0,\ldots,x_n\in W_+\cap\mathscr U\) be a bridge chain. For each chart edge
\((x_i,x_{i+1})\) in chart \(R_i\), assume a separately calibrated
content modulus
\(d_C(c(x_i),c(x_{i+1}))\le
\eta_{R_i}(d_{\widehat Q}(x_i,x_{i+1}))\).
For each conjugacy edge assume a calibrated phenomenal content
isometry \(\sigma_i:C\to C\) and the separate content-transport law
$c(x_{i+1})=\sigma_i c(x_i)$. A reversed conjugacy needs an inverse isometry or a separately calibrated reverse action. Give a chart edge the identity
isometry and cost
\(q_i=\eta_{R_i}(d_{\widehat Q}(x_i,x_{i+1}))\). Give a conjugacy
edge its \(\sigma_i\) and cost \(q_i=0\). If
\(\Sigma=\sigma_{n-1}\circ\cdots\circ\sigma_0\), then
\begin{equation}
 d_C\bigl(c(x_n),\Sigma c(x_0)\bigr)
 \le \sum_{i=0}^{n-1}q_i.
 \label{eq:typed-chain-bound}
\end{equation}
A held-out pair of independently calibrated content anchors exceeding
this bound refutes the chosen content moduli, correspondences, or
content-transport law. Neither occurrence propagation nor this bound
determines affect or duration without their distinct bridge premises.
\end{prop}
\begin{proof}\label{loc:core-physical-7417}
Each conjugacy isometry preserves content distances. Apply the
triangle inequality after transporting the earlier chain error by
the current isometry, then iterate. All vertices lie in
\(W_+\cap\mathscr U\), so their content observables and represented-law
distances are defined.
\end{proof}

Observations reserved for testing can distinguish the bridge assumptions. Opposite
independently assessed occurrence anchors in one bridge component
contradict \eqref{eq:finite-resolution-law} or causal covariance.
Two positive content anchors violating \eqref{eq:typed-chain-bound}
contradict the declared content moduli or label transport. Two
independently assessed affect anchors with the same \(A_P\) signature
but different scalar affect contradict a deterministic affect map.
More generally, they must obey \eqref{eq:affect-anchor-test} for the
predeclared \(L_A\). Within one calibrated temporal class, equal
\(\theta\) increments with unequal experienced durations contradict
the proposed clock law. Model performance or self-report alone cannot settle these tests. They require independent assessments of experience and empirical evidence that the physical comparison includes all relevant distinctions.

\begin{prop}[Quantitative falsifier for an affect bridge]\label{loc:core-physical-7440}
\label{prop:affect-bridge-falsifier}
Let \(a,b\in A_+\) have independently assessed phenomenal affect
coordinates \(y_a=A_{\mathscr E}(\Phi(a))\) and
\(y_b=A_{\mathscr E}(\Phi(b))\) in a metric space \((Y,d_Y)\).
Let \(z_a=A_P(a,o)\), \(z_b=A_P(b,o)\) be their measured physical
affect signatures in a metric space \((Z,d_Z)\). For any proposed
\(L\)-Lipschitz psychophysical map \(G:Z\to Y\) with error at most
\(\varepsilon\) on both anchors,
\[
 d_Y(y_a,y_b)\le Ld_Z(z_a,z_b)+2\varepsilon.
\]
Thus if the observed phenomenal separation exceeds the physical
signature separation multiplied by \(L\), every such bridge has
anchor error at least
\(\frac12[d_Y(y_a,y_b)-Ld_Z(z_a,z_b)]_+\). The bound is
diagnostic only when \(L\) is fixed independently of the tested anchor
pair rather than fitted after seeing it.
In particular, two anchors with exactly the same physical signature
and different independently assessed affect cannot be fitted by a
zero-error deterministic \(G\) on that signature.
\end{prop}
\begin{proof}\label{loc:core-physical-7462}
Apply the triangle inequality through \(G(z_a)\) and \(G(z_b)\).
\[
 d_Y(y_a,y_b)
 \le d_Y(y_a,G(z_a))+d_Y(G(z_a),G(z_b))
      +d_Y(G(z_b),y_b)
 \le 2\varepsilon+Ld_Z(z_a,z_b).
\]
Rearrange the inequality and use the nonnegativity of the error.
\end{proof}

If independently assessed affect differs on a fibre, the bound can require
a richer physical signature that includes, for example, modelled cause,
controllability or the actual work debit. The bound tests the calibration
of affect without inferring a feeling from an energy budget.

\begin{cor}[Temporal-scale transfer under matched dynamics]\label{loc:core-physical-7479}
\label{cor:temporal-transport}
Suppose a time-preserving conjugacy maps a calibrated interval of
\(x\) to one of \(y\), preserves the physical model-evaluation measure
\(\nu_M\) of \eqref{eq:bridge-clock}, and transports the actual phenomenal episodes by an isometry preserving independently assessed duration. If the temporal
bridge of Proposition~\ref{prop:temporal-bridge} gives
\(D_x=k_x\theta_x\) and \(D_y=k_y\theta_y\) on those intervals, with
\(\theta_x>0\), then \(k_x=k_y\). Without a matching conjugacy or a
separate duration-invariance law, the constants may differ.
\end{cor}
\begin{proof}\label{loc:core-physical-7490}
The physical correspondence gives \(\theta_y=\theta_x>0\).
Duration preservation gives \(D_y=D_x\). Therefore
\(k_y\theta_x=k_x\theta_x\) and the constants agree.
\end{proof}

The proposed occurrence law treats a change of material encoding as preserving occurrence when a verified conjugacy matches the full intervention interface, work transactions and lineage support. This covariance premise strengthens path-only propagation. A reliable difference in occurrence across such an arrow would refute it. The loop test additionally assumes content transport, the affect test assumes a calibrated affect map, and temporal transfer requires the clock law and preservation of both increments and phenomenal duration.

For regionwise transport, anchor coverage suffices for the identity
\(\chi=\mathbf1_{\mathscr U}\). If both physical regions of the quotient are locally path-connected, each unanchored transport class admits either occurrence value under these premises. Without this topological condition, continuity can constrain an unanchored class, as in the convergent sequence following Theorem~\ref{thm:anchored-propagation}. For the separate finite-resolution law, Theorem~\ref{thm:finite-resolution-propagation} establishes the freedom of uncovered graph components directly.

\subsection{Vanishing causal coupling and the occurrence bridge}\label{ext:9123}
\label{sec:v6-vanishing-coupling}

Definition~\ref{def:physical-self-model}(4) requires a selective
register intervention to change a revision gate or preparatory
choice in at least one matched state. It imposes no positive lower
bound on the change. The finite-resolution bridge, by contrast,
assigns an isolated phenomenal no-episode point and requires binary
occurrence to be locally constant within a predeclared comparison
chart. The following family tests whether these two conditions are compatible.

Fix a material core, assumed here to be living, that pays for an on-board register,
own-state sensor, update, and joint counterfactual readout, satisfying
conditions 1--3 of Definition~\ref{def:physical-self-model} and
retaining work and repair slack throughout the comparison. At each
decision epoch the readout supplies a bit representing the predicted relation
\(r_t\). A physical coin \(U_t\sim\mathrm{Unif}[0,1]\), fresh and uniform conditional on the pre-call history and clamp in each epoch, sets a revision-preparation gate to \(a_1\) exactly
when $r_t=1$ and $U_t<\lambda$. Otherwise it sets $a_0$.
Let $x_\lambda$, $0\le\lambda\le\lambda_0\le1$ with $\lambda_0>0$, denote the
resulting implementations. The two preparations are materially
distinguishable, and all their work and damage debits are explicitly
bounded and funded. The coin probability is a physical coupling
parameter, not a phenomenal or life label.
The interventions in this comparison share the same interface. They permit at most one potential call per epoch. They cannot read the coupling or the unused coin, amplify a difference by making additional calls, or detect it through another channel. Until the first call yielding different outcomes, the plant, readouts, intervention and physical accounts coincide under common randomness.
Assume that every other physical condition holds throughout the prescribed interval and that no alternative channel links the readout to choice at zero coupling. The interventions may clamp the predicted bit at a reachable matched state, leaving the gate randomness unchanged. Merely prohibiting a change of $\lambda$ would be insufficient. Observing whether $\lambda>0$ would distinguish each positive coupling from zero with total variation one.

\begin{prop}[Explicit vanishing-coupling family]\label{loc:core-physical-7536}
\label{prop:v6-vanishing-family}
For every \(\lambda>0\), selective intervention setting the
predicted-relation bit from zero to one changes the probability of
\(a_1\) by \(\lambda\), so \(x_\lambda\) satisfies condition 4 and
belongs to the proposed physical self-model region \(\mathscr U\).
At \(\lambda=0\), no intervention on that readout can change the
gate. If no other readout-to-choice channel exists, \(x_0\notin
\mathscr U\).

Suppose all \(x_\lambda\) belong to one comparison chart declared
independently of \(\mathscr U\) and \(\Phi\), the common intervention
interface obeys these restrictions, and the \emph{pathwise}
normalised ledger-vector diameter through each compared horizon is bounded by
\(B\). Coupling two implementations with the same plant and coin
randomness gives, for every intervention and horizon \(k\),
\[
 \operatorname{TV}(P_{x_\lambda}^I,P_{x_0}^I)
 +\|L_{x_\lambda}^I-L_{x_0}^I\|_1
 \le (1+B)k\lambda.
 \tag{\thesection-VCa}\label{eq:v6-coupling-distance}
\]
Hence the intervention pseudometric obeys
\(d_*(x_\lambda,x_0)\le2(1+B)\lambda\to0\).
For sufficiently small \(\lambda>0\), the quantitative
boundary-independent occurrence bridge of Assumption~\ref{ass:finite-resolution-bridge} and the proposed exact identity
\(\chi=\mathbf1_{\mathscr U}\) cannot both hold.
\end{prop}
\begin{proof}\label{loc:core-physical-7565}
Clamping to one instead of zero changes the gate probability by $\lambda$. Couple any $0\le u\le v\le\lambda_0$ with a common seed and $k$ uniform draws, padding unused calls. Outside $\bigcup_{i\le k}\{u\le U_i<v\}$, with indices starting at one, induction over the calls gives identical gate results, observations, adaptive choices and accounts. This exceptional set has probability at most $k(v-u)$. The difference of any response event probabilities is bounded by that probability. The norm of the mean ledger difference is at most the mean norm of the difference, bounded by $Bk(v-u)$. Setting $u=0$ gives \eqref{eq:v6-coupling-distance}. Since $\sum_{k=1}^m k2^{-k}=2-(m+2)2^{-m}$ by induction, summing gives $d_*(x_u,x_v)\le2(1+B)|u-v|$, including the
displayed bound. Since the predeclared chart modulus
\(\omega_R\) is continuous at zero with \(\omega_R(0)=0\),
\(\omega_R(d_*(x_\lambda,x_0))<2\) for sufficiently small
\(\lambda\). Its bridge law then forces equal binary occurrence,
whereas \(\chi=\mathbf1_{\mathscr U}\) assigns opposite values.
\end{proof}

\begin{cor}[Moving the threshold does not remove the conflict]\label{loc:core-physical-7574}
\label{cor:v6-threshold-not-repair}
In a predeclared common chart containing a physically continuous
coupling interval, any nonconstant binary occurrence rule with a
single finite threshold \(\lambda_c\) conflicts with the same
quantitative bridge whenever the comparison metric tends to zero
across that threshold. A positive minimum coupling requirement merely shifts the discontinuity.
\end{cor}
\begin{proof}\label{loc:core-physical-7583}
Choose pairs of coupling parameters with different occurrence values such that both parameters tend to \(\lambda_c\). At an endpoint, keep that endpoint fixed and approach it from the other class. Their paired physical laws have intervention distance
tending to zero by the same common-randomness argument with
\(|\lambda-\lambda'|\) in place of \(\lambda\).
The chart law forces equal occurrence for sufficiently close pairs,
contradicting the threshold assignment.
\end{proof}

This conditional incompatibility does not establish that the family occurs in nature or that $x_0$ lacks experience. Retaining a binary hypothesis requires checking the physical gap over every applicable chart and the regularity law itself. Alternatively, one can test a different occurrence criterion. A chart boundary selected after observing a conflict would remove a prediction. A continuous scalar grade has a different logical status, examined below.

The physical axioms permit both \(\chi(x_0)=0\) and
\(\chi(x_0)=1\), and likewise permit either value on a reactive regulator whose outward behaviour suggests no experience unless independent phenomenal evidence
or a psychophysical law decides it. Thus \(\mathscr U\) is neither
proved sufficient nor proved necessary for experience by physical
model construction. Positive and negative first-person anchors,
their coverage, and a defensible bridge law remain independent
premises. The regionwise anchored-stability bridge permits
a discontinuity at \(\partial\mathscr U\). In that case the
finite-resolution crossing prediction requires a physically justified
restriction or exclusion. The applicable psychophysical principle
must be specified and tested.

\subsection{Exact compatibility of a binary occurrence identity}\label{ext:9242}
\label{sec:v6-binary-bridge-compatibility}

Write \(\mathscr U\) for the region satisfying the physical self-model criterion above, \(d_*\) for the predeclared intervention
pseudometric, and \((R,\omega_R)\) for each comparison chart and its
modulus in Assumption~\ref{ass:finite-resolution-bridge}. Use the
comparison family \(\mathscr G_0\) fixed independently of membership.
The exact proposed occurrence identity is
\(\chi_U(x)=\mathbf1_{\mathscr U}(x)\).

\begin{thm}[Necessary and sufficient chart compatibility]\label{loc:core-physical-7618}
\label{thm:v6-chart-compatibility}
The binary assignment \(\chi=\chi_U\) satisfies every inequality
and conjugacy clause of Assumption~\ref{ass:finite-resolution-bridge}
exactly under the following two conditions.
\begin{enumerate}
\item For every predeclared chart \(R\) and every
\(x\in R\cap\mathscr U\), \(y\in R\setminus\mathscr U\),
\(\omega_R(d_*(x,y))=2\).
\item Every verified \(\psi:x\rightsquigarrow y\) in
\(\mathscr G_0\) preserves membership in \(\mathscr U\).
\end{enumerate}
Equivalently, \(\mathscr U\) must be a union of connected components
of the physical bridge graph defined in Theorem~\ref{thm:finite-resolution-propagation}. Compatibility alone does
not \emph{derive} the occurrence identity. That further inference
still needs independently assessed positive and negative anchors
covering the respective graph components or another psychophysical
premise.
\end{thm}
\begin{proof}\label{loc:core-physical-7638}
For a pair on the same side of \(\mathscr U\), the left side of
the bridge inequality is zero. For a cross-boundary pair it is
exactly two. Since \(0\le\omega_R\le2\), the inequality then
holds exactly when \(\omega_R(d_*(x,y))=2\). The conjugacy law
holds exactly when membership is the same at its endpoints. This
proves necessity and sufficiency. A bridge-graph edge joins two points precisely when the chart modulus for the pair is below two or a verified conjugacy links them, so the two conditions say that no edge crosses the
physical boundary. The last statement follows from the uncovered
component construction in Theorem~\ref{thm:finite-resolution-propagation}. An unanchored component
still permits either binary value under the bridge law.
\end{proof}

\begin{cor}[Connected-chart obstruction and required gap]\label{loc:core-physical-7653}
\label{cor:v6-connected-chart-obstruction}
Suppose one predeclared chart \(R\) is connected in the topology
induced by the quotient of \(d_*\), and its modulus is continuous
at zero with \(\omega_R(0)=0\). If both
\(R\cap\mathscr U\) and \(R\setminus\mathscr U\) are nonempty,
the binary identity and Assumption~\ref{ass:finite-resolution-bridge} are incompatible.
More generally, compatibility requires a positive chart-specific
distance gap across any proposed boundary. In particular, for a
predeclared linear modulus
\(\omega_R(t)=\min\{2,L_Rt\}\) with \(L_R>0\),
every cross-boundary pair in \(R\) must satisfy
\[
 d_*(x,y)\ge\frac{2}{L_R}.
 \tag{\thesection-BR1}\label{eq:v6-physical-gap}
\]
If the right side exceeds the chart's diameter, at most one physical class can occur in that chart under the identity.
\end{cor}
\begin{proof}\label{loc:core-physical-7673}
Continuity at zero gives \(\varepsilon_R>0\) with
\(\omega_R(t)<2\) for \(0\le t<\varepsilon_R\).
The equivalence classes of finite
\(\varepsilon_R\)-chains are open in the chart. Their complements
are unions of other open classes. Connectedness therefore leaves
one class, and every pair in the chart lies in the same bridge
component. Theorem~\ref{thm:v6-chart-compatibility} then rules out
a nonconstant \(\chi_U\). The general positive-gap statement follows because every cross-boundary pair must have
\(d_*(x,y)\ge\varepsilon_R\). For the displayed linear
modulus, equality to two holds exactly at distances at least
\(2/L_R\).
\end{proof}

Indeed, the boundary-independent bridge forces \emph{any} binary
occurrence assignment to be constant on such a connected chart,
whether or not SRC's proposed physical predicate is used. A chart
that truly spans a conscious-to-unconscious transition cannot be
both connected in this metric and governed by that binary modulus.

The Bernoulli-gate family of Proposition~\ref{prop:v6-vanishing-family} is a concrete obstruction whenever
its implementations belong to one predeclared chart. The same
common-randomness coupling bounds
\(d_*(x_\lambda,x_{\lambda'})\) by a constant times
\(|\lambda-\lambda'|\). A nonzero coupling can be made
arbitrarily weak while the physical self-model predicate still
holds, and \(\lambda=0\) fails its causal-use clause. A positive
threshold for ``enough'' causal use relocates the boundary within
the continuous family. It does not create the gap \eqref{eq:v6-physical-gap}.

An independently established physical gap remains logically
possible. It would require the relevant implementation family to
have no realisable, comparable intermediate coupling states, or to
undergo a genuine discontinuity in the aligned intervention laws.
Examples to investigate include a discrete physical architecture
with a smallest nonzero causal transaction or a singular collective
transition whose comparison signature jumps. Neither a finite
measurement resolution nor a chosen numerical threshold establishes
such a gap. The present reaction and gating classes admit
continuous variation of the rates or the gate probability. A gap requires an additional mechanism.

Any separation between charts must follow from the apparatus and measurement protocol, specified before considering
\(\mathscr U\), anchor labels, or the result of the bridge test.

\subsubsection*{Binary and graded hypotheses}
One option for retaining $\chi=\mathbf1_{\mathscr U}$ is the regionwise anchored law of Assumption~\ref{ass:anchored-stability}. It allows discontinuity at the physical boundary. Independently justified anchors with path-component coverage suffice there, and an additional transport law can extend their reach. The assumptions give no ordering that identifies a minimal change to the law. Discarding just those comparisons that conflict with the proposed identity would retain more inequalities at the cost of an independent test.

Under the regionwise law, opposite anchors can be arbitrarily close across $\partial\mathscr U$. This gives up the cross-boundary test of Theorem~\ref{thm:finite-resolution-propagation} while retaining propagation within connected regions. The proposed physical classification thus determines the domains on which continuity is required.

A second option retains a boundary-independent physical modulus and applies it to a separately calibrated
\emph{graded phenomenal observable} \(q:\mathscr P\to[0,1]\),
with \(q(x_\lambda)\to0\) as \(\lambda\downarrow0\).
One may still hypothesise
\(\chi=\mathbf1_{\{q>0\}}=\mathbf1_{\mathscr U}\). If the entire phenomenal distance is now $|q(x)-q(y)|$, absence is no longer isolated from weak positive episodes. Continuity of a scalar projection alone does not force that conclusion for the full type. For example, a distance that includes the absolute difference of the occurrence indicators still separates the two strata even as the scalar differences approach zero. The choice of metric and its empirical calibration therefore remain substantive premises.

Arguments about gradual functional replacement, including
the fading-qualia argument of \citet{histFading},
provide philosophical context but do not establish either bridge.

\section{From passive chemistry to an executed continuation model}\label{ext:9401}
\label{sec:full-chain}

Let \(X\) be the complete, nonexplosive, right-continuous strong Markov
material process, including controller memory and all paid work, repair,
revision, and model transactions. Use measurable stopped states and future path kernels, with jointly measurable tests for a variable deadline. For conclusions about experience, assume measurability of the corresponding episode events. Let \(D\) be absorbing lineage failure,
\(\mathcal R\) the measurable set of materially maintained revisable
organisations (a revision target, not an independently established
basal-life set), and \(A\subseteq\mathcal R\) a measurable set of
\emph{activated candidate configurations}. Membership in \(A\) means that
the system has assembled and powered the specified ports, register, mechanisms for updating and counterfactual readout, connector to its own lineage and causal coupling to choice. Their presence is certified by the interventions
in Definition~\ref{def:physical-self-model}, not by action traces or an
observer's decoder. The physical state and generator determine the
certificate. Mere entry into \(A\) need not sustain operation
for any positive time. Let \(T_R,T_A,T_D\) be the
first hitting times, assumed to be stopping times with actual entry:
\(X_{T_R}\in\mathcal R\) and \(X_{T_A}\in A\) almost surely on
finite pre-failure hits. Right continuity gives attainment for closed targets. Actual jump entry also suffices. A bare infimum for an open target need not.

For a fixed \(h>0\), let \(E_h\) be the measurable event on a
post-activation path segment \([0,h]\) that the same lineage remains in its declared nonfailure organisation,
keeps its model apparatus powered and work-funded throughout that segment,
and completes at least one cycle in which it updates from its own sensors, produces a coherent joint readout for at least two represented action paths (including an unchosen path) and uses the readout to control a revision or preparatory gate.
The selective intervention certificate remains a property of the physical
apparatus. It need not be imposed as an intervention on the ordinary path.
Put \(r_h(y)=\Pr_y(E_h)\) for \(y\in A\). This definition separates a
model-capable configuration from an actually witnessed ongoing model.

\begin{thm}[Exact two-stage origin law and operational witness]\label{loc:core-physical-7769}
\label{thm:full-chain}
For an initially inactive state \(x_0\), define the measure of first entry into a revisable core and the subsequent activation law by
\[
 \nu_R(du,dx)=\Pr_{x_0}\{T_R\in du,\ X_{T_R}\in dx,\ T_R<T_D\},
 \qquad
 F_A(x,v)=\Pr_x\{T_A\le v,\ T_A<T_D\}.
\]
Then for every finite \(T\ge0\),
\begin{align}
 \Pr_{x_0}\{T_A\le T,\ T_A<T_D\}
 &=\int_{[0,T]\times\mathcal R}
       F_A(x,T-u)\,\nu_R(du,dx),
       \label{eq:full-chain-exact-activation}\\
 \Pr_{x_0}\{T_A\le T,\ T_A<T_D,\ E_h\circ\theta_{T_A}\}
 &=\int_{[0,T]\times\mathcal R}
   \mathbb E_x\!\left[
     \mathbf1_{\{T_A\le T-u,\ T_A<T_D\}}
     r_h(X_{T_A})\right]\nu_R(du,dx).
       \label{eq:full-chain-exact-episode}
\end{align}
Here \(\theta_{T_A}\) shifts the path to its first activation time. The indicator-weighted score is taken as zero off the indicated hit event. Later attempts after a failed first window are excluded from this calculation. The event on the left of the second equation is a funded episode of model operation fully observed by time \(T+h\). No independence of core entry and
activation, nor a uniform activation bound over all revisable states, is
needed.

Replace any negative probability bound by zero. If
\(\Pr_{x_0}\{T_R\le t,T_R<T_D\}\ge b(t)\),
\(F_A(x,s)\ge m(s)\) for \(\nu_R\)-almost every core-entry state with
\(T_R\le t\), and \(r_h(y)\ge r>0\) for every activation state reached
from those core entries, then
\begin{equation}
 \Pr_{x_0}\{\text{an executed model episode is witnessed by }
                 t+s+h\}\ge b(t)m(s)r.
 \label{eq:full-chain-episode-bound}
\end{equation}
Setting \(r=1\) in this argument requires the post-activation dynamics to
guarantee the complete operational episode. If an independently justified
phenomenal bridge applies to \emph{every completed episode} counted here,
including its required pointed-process membership in \(\mathscr U\), the same expression gives a lower bound on the probability of a corresponding
experience-bearing episode by \(t+s+h\). Without that bridge, the conclusion is entirely physical.
\end{thm}
\begin{proof}\label{loc:core-physical-7815}
Since \(A\subseteq\mathcal R\), a path reaching \(A\) before failure
first enters \(\mathcal R\) no later than its activation time. Strong
Markov conditioning at \(T_R\), including paths with \(T_A=T_R\), and
disintegration over \((T_R,X_{T_R})\) give
\eqref{eq:full-chain-exact-activation}. Conditioning again at \(T_A\)
gives the inner factor \(r_h(X_{T_A})\) and proves
\eqref{eq:full-chain-exact-episode}. Restrict the entrance integral to
\(T_R\le t\) and \(T_A-T_R\le s\). Apply the stated bounds. Then
\(T_A+h\le t+s+h\) on this event. The bridge implication is an
additional premise applied only to these completed episodes.
\end{proof}

\begin{cor}[Probability of an episode covered by positive anchors]\label{loc:core-physical-7828}
\label{cor:covered-episode-probability}
In Theorem~\ref{thm:full-chain}, suppose each completed operational
episode has a measurable classification of its post-activation path segment, including its initial state,
\(\Xi_h\in\mathscr P\), and \(W_+\cap\mathscr U\) is measurable for
that classification. Put
\(E_h^+=E_h\cap\{\Xi_h\in W_+\cap\mathscr U\}\) and
\(r_h^+(y)=\Pr_y(E_h^+)\). Replacing \(r_h\) by \(r_h^+\) in
\eqref{eq:full-chain-exact-episode} gives the exact physical
probability of a completed episode whose pointed process is in a class covered by positive anchors. Under Assumption~\ref{ass:finite-resolution-bridge} and the independently assessed
positive-anchor values, that probability is a lower bound on the probability of an operational episode accompanied by experience. If the entrance and
activation bounds of Theorem~\ref{thm:full-chain} hold and
\(r_h^+(y)\ge r_+>0\) on the relevant activation states, then
\[
 \Pr\{\text{an experience-bearing operational episode by }t+s+h\}
 \ge b(t)m(s)r_+.
\]
No assertion about unanchored completed episodes is needed.
\end{cor}
\begin{proof}\label{loc:core-physical-7850}
The measurable subevent \(E_h^+\) is post-activation, so strong Markov
conditioning at \(T_A\) replaces \(r_h\) with \(r_h^+\) in the same
disintegration. Theorem~\ref{thm:finite-resolution-propagation}
gives \(\chi(\Xi_h)=1\) on that event. Restriction to core entry by \(t\)
and activation within a further \(s\), followed by the stated
uniform lower bounds, gives the last inequality.
\end{proof}

The activation law can be computed without positing a universal circuit
grammar. The next result uses only the actual, work-paid local reaction
graph of the material lineage. A physical model certificate is checked at
the destination states. The innovation reactions do not query that
certificate or target a successful word.

\begin{thm}[Probability and timing of model formation by funded local changes]\label{loc:core-physical-7865}
\label{thm:origin-generator-episode}
Suppose the pre-activation regulatory and resource states form a finite
set \(P\subseteq\mathcal R\setminus A\), the reachable activation set
\(A\) is finite, every edge is an actual paid reaction of the same
lineage, and the process stays in \(P\) until its first entry into
\(A\cup D\), which occurs almost surely from every state of \(P\). Its transient subgenerator
on \(P\) is \(G\). Let
\(B_{xy}\) be the actual transition rate from \(x\in P\) into
\(y\in A\). \(G\) includes all safe nonselective turnover and reset
loops. Put \(\mathbf b=B\mathbf1\) and
\(\mathbf r_h=(r_h(y))_{y\in A}\). For any \(x\in P\),
\begin{align}
 F_A(x,s)
 &=\left[\int_0^s e^{Gu}B\mathbf1\,du\right]_x,
 &\Pr_x\{T_A<T_D\}
 &=\bigl[(-G)^{-1}B\mathbf1\bigr]_x,
 \label{eq:origin-exact-activation}\\
 W_h(x,s)
 &:=\Pr_x\{T_A\le s,T_A<T_D,E_h\circ\theta_{T_A}\}
  =\left[\int_0^s e^{Gu}B\mathbf r_h\,du\right]_x,
 &W_h(x,\infty)
 &=\bigl[(-G)^{-1}B\mathbf r_h\bigr]_x.
 \label{eq:origin-exact-witness}
\end{align}
Moreover,
\[
 \mathbb E_x[T_{A\cup D}]=[(-G)^{-1}\mathbf1]_x,
 \qquad
 \mathbb E_x[T_A\mid T_A<T_D]
 =\frac{[(-G)^{-2}B\mathbf1]_x}
        {[(-G)^{-1}B\mathbf1]_x}
\]
when the denominator is positive. Conditional on the fixed-length
witness event, its completion time \(T_A+h\) has mean
\[
 h+\frac{[(-G)^{-2}B\mathbf r_h]_x}
          {[(-G)^{-1}B\mathbf r_h]_x}
\]
when that denominator is positive. Thus the entrance integral in
\eqref{eq:full-chain-exact-episode} is explicit, using
\(W_h(x,T-u)\), whenever the distribution of first entry into a revisable core is supported on \(P\).

For each \(s>0\), and also in the infinite-horizon limit, the first-activation witness has positive probability exactly when a positive-rate paid path from \(x\) stays in \(P\) until its final edge to a state \(y\in A\) with \(r_h(y)>0\). If no such path exists, no amount of
time, fuel flux that leaves the generator unchanged, or selection among
survivors creates that first-activation witness.
\end{thm}
\begin{proof}\label{loc:core-physical-7914}
The transient occupation kernel before absorption is \(e^{Gu}\).
The density of first activation at time \(u\) into \(y\) is
\([e^{Gu}B]_{xy}\). Integrating it proves the finite-time formulae.
Strong Markov conditioning at activation supplies \(r_h(y)\).
Almost sure absorption from each of the finitely many starts makes the maximum row sum of \(e^{Gu}\) tend to zero. At some fixed time it is below one, so the semigroup property gives geometric decay at multiples of that time and exponential decay overall. Integrating the derivative of \(e^{Gu}\) gives \(\int_0^\infty e^{Gu}du=(-G)^{-1}\), while integration by parts gives
\(\int_0^\infty u e^{Gu}du=(-G)^{-2}\), proving the eventual and
mean-time formulae. Every displayed integrand is nonnegative. In a finite jump chain, a positive-rate path in \(P\) followed by an activation
edge into a state with \(r_h>0\) has positive probability of occurring
within any \(s>0\). Conversely, without such a path every term in the
nonnegative path expansion is zero. Resets require no separate
independence assumption because they are transitions inside \(G\).
\end{proof}

\begin{prop}[A rate certificate for an ongoing funded model]\label{loc:core-physical-7929}
\label{prop:origin-cycle-rate}
Suppose the post-activation dynamics form a nonexplosive pure-jump process. Assume that \(K\subseteq A\) is support closed under its actual post-activation generator, that all its states preserve the same living lineage and cover every work and repair cost, and that its apparatus has the
physical self-model intervention certificate. From every \(y\in K\),
assume a sequence of \(k\ge1\) required, physically executed update,
joint-readout, and causal-use reactions stays in \(K\) and completes
one model cycle, with all prefixes supported through the window. At stage $i$, the required rate is at least $\lambda_i>0$ and the total exit rate, including this reaction, is at most $\Lambda_i<\infty$, uniformly over the reached stages. Count every competing marked event in this total. Include in the required rate only outcomes from which the remaining stages are available with the stated bounds. If instead only the competing rate is bounded by $D_i$, use $\Lambda_i=\lambda_i+D_i$ in the following formula.

Then for every \(h>0\),
\begin{equation}
 \inf_{y\in K}r_h(y)\ \ge
 c_h:=\prod_{i=1}^{k}
 \frac{\lambda_i}{\Lambda_i}
 \left(1-e^{-\Lambda_i h/k}\right)>0.
 \label{eq:origin-cycle-bound}
\end{equation}
Every lineage reaching \(K\) remains materially alive and
model-capable forever. Under the same uniform cycle bound it executes
infinitely many such funded model cycles almost surely. Support closure
alone ensures persistence of the activated architecture, but does not
force an update/readout/use cycle within a specified finite window.
\end{prop}
\begin{proof}\label{loc:core-physical-7954}
At stage \(i\), the chance that the required reaction is the next
event and occurs within \(h/k\) is at least
\(\int_0^{h/k}\lambda_i e^{-\Lambda_i u}du\), the \(i\)th factor in
\eqref{eq:origin-cycle-bound}.
For a competing-rate bound, thinning to a desired clock of rate $\lambda_i$ and adding adverse proposals to rate $D_i$ gives the same lower factor with that substitution. Any additional desired event before the thinned clock also succeeds at this stage. Multiplying the conditional bounds gives the stated lower bound on the probability of completing the sequence within \(h\). Support closure keeps the model powered,
paid, and in the same lineage for the full interval, so this event is
contained in \(E_h\). Reapply the bound at successive windows of length
\(h\): conditional on any past in \(K\), the probability of no complete cycle
in the next \(N\) windows is at most \((1-c_h)^N\). Thus a new cycle
eventually occurs after each fixed grid time almost surely, hence
infinitely many cycles occur. Support closure supplies material
persistence separately.
\end{proof}

\begin{thm}[Finite time to the first executed model episode]\label{loc:core-physical-7970}
\label{thm:recurrent-operational-onset}
Let \(K\subseteq A\) be support closed for the actual post-activation
dynamics of one material lineage, including any continuous evolution. Use the same measurable, attained pre-failure stopping-time convention for \(T_K\) as for \(T_A\). Suppose every state of \(K\) keeps the
model apparatus powered, retains its causal intervention certificate,
and pays its idle, update, readout, decision, and repair costs from the
declared work ledger. Fix \(h>0\). From every \(y\in K\), suppose the
conditional probability of completing a full own-sensor update, joint
two-action counterfactual readout, and causal-use cycle entirely within
the next \(h\) units of time is at least \(c_h>0\). The rate certificate
\eqref{eq:origin-cycle-bound} is one sufficient way to establish this
premise in a pure-jump process.

After the first hit \(T_K\), partition time into successive intervals
of length \(h\). Let \(S_h\) be the end of the first such interval that
contains a complete funded model cycle, and put \(S_h=\infty\) if
\(T_K=\infty\). Conditional on \(T_K<T_D\), for every integer \(n\ge1\),
\begin{align}
 \Pr\{S_h-T_K>nh\mid\mathcal F_{T_K}\}
 &\le(1-c_h)^n,
 \label{eq:recurrent-episode-tail}\\
 \mathbb E[S_h-T_K\mid\mathcal F_{T_K}]
 &\le h/c_h.
 \label{eq:recurrent-episode-mean}
\end{align}
In particular,
\(\Pr_{x_0}\{S_h<\infty\}=\Pr_{x_0}\{T_K<T_D\}\), and for any
finite \(T\),
\begin{equation}
 \Pr_{x_0}\{S_h\le T+nh\}
 \ge\bigl[1-(1-c_h)^n\bigr]
       \Pr_{x_0}\{T_K\le T,T_K<T_D\}.
 \label{eq:recurrent-full-chain}
\end{equation}
The activation term on the right is exactly the first-entry integral
\eqref{eq:full-chain-exact-activation}, with \(K\) in place of \(A\).
In the finite paid reaction class it is calculated by
\eqref{eq:origin-exact-activation} when the activation target in that
theorem is exactly \(A=K\). If that class starts from
\(x\in P\), remains in \(P\) until \(K\cup D\), and its matrix
\(B\) lists exits into \(K\), then, whenever activation has positive
probability,
\begin{equation}
 \mathbb E_x[S_h\mid T_K<T_D]
 \le
 \frac{[(-G)^{-2}B\mathbf1]_x}
      {[(-G)^{-1}B\mathbf1]_x}
 +\frac{h}{c_h}.
 \label{eq:recurrent-origin-mean}
\end{equation}
Thus in this finite transient pre-activation class, a positive-rate
paid route to \(K\) and uniformly funded operation give a finite
conditional mean time to an \emph{executed} model without a
universal gate grammar. In general, \eqref{eq:recurrent-episode-mean}
bounds only the delay after activation. When activation has positive
probability, the conditional mean of \(S_h\) is finite exactly when
that of \(T_K\) is finite, since \(S_h\ge T_K\) and the additional
mean delay is bounded by \(h/c_h\). The entrance mean can be
infinite in the countable setting of Theorem~\ref{thm:countable-birth}. For example, from pre-activation count \(n=0,1,\ldots\), let activation and an increment each have rate \(2^{-n-1}\), with no death. Starting at zero, activation is almost sure but the mean wait is \(\sum_{n\ge0}2^{-n}2^n=\infty\).
A phenomenal conclusion still needs the independent bridge on
the completed episode.
\end{thm}
\begin{proof}\label{loc:core-physical-8026}
Support closure keeps the lineage in \(K\) after activation. Conditional
on the full past at the beginning of each length-\(h\) interval, the
chance of a complete cycle in that interval is at least \(c_h\).
Iterating conditional failure probabilities yields
\eqref{eq:recurrent-episode-tail}. Summing its geometric tail over
intervals gives \eqref{eq:recurrent-episode-mean}. This also proves
\(S_h<\infty\) almost surely on \(\{T_K<T_D\}\). On
\(\{T_K\le T,T_K<T_D\}\), a successful cycle in the first \(n\)
windows makes \(S_h\le T_K+nh\le T+nh\). Conditioning at \(T_K\)
proves \eqref{eq:recurrent-full-chain}. In the finite class, strong
Markov conditioning at \(T_K\) and the phase-type conditional mean in
Theorem~\ref{thm:origin-generator-episode} give
\eqref{eq:recurrent-origin-mean}.
\end{proof}

\begin{prop}[Formation of a funded model through three local contacts]\label{loc:core-physical-8042}
\label{prop:three-contact-model-origin}
There is a finite pure-jump reaction system with an initially
model-free, fuel-maintained revisable lineage, no universal circuit
grammar, and no target-aware reset, in which a physically executed
two-action own-continuation model forms almost surely in finite mean
time. The following construction gives such a system.

The host has a support-closed core for ordinary repair and revision and an on-board model-work reserve \(e=4\) supplied by its own fuel
transducer. Use a finite core with maintenance clocks independent of the apparatus. Maintenance neither interrupts an apparatus stage nor changes the host's integrity type. Treat cumulative transfers as marks on transitions, with the operational state retaining all stocks needed for future decisions. Three initially unconnected local contact sites can acquire
the following functions in order: a latch receiving the host's own
binary integrity signal \(\theta\) and a binary environmental ligand
\(z\), a fork with two action-conditioned output lines, and a route
gate driven by those lines. With \(i\in\{0,1,2,3\}\) completed contacts,
the actual paid attachment channels are \(i\to i+1\) at rate
\(\lambda>0\) for \(i=0,1,2\). At \(i=3\), a paid local energising
reaction enters a connected state \(K_0\) at rate \(\lambda\).
For \(i=1,2,3\), ordinary nonselective turnover induces the transition \(i\to0\)
at rate \(\tau>0\), regardless of whether a candidate is close to
completion. Every attachment, energising, and turnover reaction first
debits one unit from this same on-board reserve and then uses an
ordinary host-transduced fuel packet to restore it. Its source supplies
at least two work-equivalent units, one delivered and at least one
exported as waste. The reserve is thus \(4\) after every such marked
reaction and never below \(3\) during its transaction. The inert
contacts do not update a register or choose a route before energising.

The connected apparatus has four recurrent stages \(K_j\),
\(j=0,1,2,3\), with reserves \(e=4-j\). Each stage advances at rate
\(\kappa>0\): \(K_0\to K_1\) senses and updates the register,
\(K_1\to K_2\) generates the two joint continuation laws,
\(K_2\to K_3\) uses them to choose a physical route, and
\(K_3\to K_0\) receives a host-transduced packet that restores three
reserve units and exports at least one unit of waste. The first three
steps each debit one reserve unit. Host idle and ordinary maintenance
costs, and any nonzero idle cost of the connected register, are paid by
an independently specified, measured basal fuel flux. No unrecorded
work is credited to the reserve. At the final step a new ligand \(z'\) is drawn
uniformly from \(\{0,1\}\). The source packet has exergy \(4+z'\),
delivers three reserve units, and exports \(1+z'\) units. The next ligand determines the packet export, so their joint law does not factorise. This export excludes dissipation of work at the three use steps, which is recorded separately.

At \(K_2\) the local contact couplings set the two validity bits
\(v_a=\mathbf1\{a=\theta\oplus z\}\), \(a\in\{0,1\}\).
The paid fork is stipulated to carry a physical readout of the
full law for each forced route. Its fixed branch table encodes
the outcome labels, the two equal ligand weights, the reserve
and export marks and the common exponential rate \(\kappa\). If the readout interface includes the core's intervening maintenance transitions, the table incorporates their independent clock law up to these stage times.
The latch supplies \(\theta,z\). Each bit selects a row of this
table. Both rows begin with an exponential wait of rate \(\kappa\)
and a one-unit use debit. For \(v_a=0\), failure follows
that debit immediately. For \(v_a=1\), a second independent wait of the same
law precedes recharge and the fair ligand draw. Thus the
two lines represent normalised joint path laws before the gate
chooses a route. The endpoint projection for route \(a\) is
\begin{equation}
 \widehat P_{\theta,z}^{a}
 =v_a\left[
  \tfrac12\delta_{(e'=4,\theta'=\theta,z'=0,
                        \Delta w_{\rm export}=1)}
  +\tfrac12\delta_{(e'=4,\theta'=\theta,z'=1,
                        \Delta w_{\rm export}=2)}
  \right]+(1-v_a)\delta_D.
 \label{eq:three-contact-joint-law}
\end{equation}
Here \(D\) is the absorbing failed-lineage material state after the
paid wrong-route use step. The full trajectory law also retains that
step's work debit and waiting time. The displayed finite mixture is
the endpoint marginal of the physically generated trajectory law.
The viable-continuation sublaw
\(Q_{\theta,z}^{a}\) is the restriction of
\(\widehat P_{\theta,z}^{a}\) to its two outcomes in which the lineage survives. The
register generates the full law, including its failure atom.
The route gate selects the line with \(v_a=1\). If the wrong route is imposed, the indispensable host component fails before the pump operates. The
focal connector is the material wire from the same host's \(\theta\)
sensor. Connecting it instead to a host with the opposite \(\theta\), or
selectively exchanging the two output-line values at fixed host state
and ligand, reverses the selected route. Thus the energised apparatus
has the own-index and causal-use certificates of Definition~\ref{def:physical-self-model}. The explicit two-line readout includes
the unchosen route's future. Under the actual gate, the set of all \(K_j\) states
is support closed and the work store stays positive.

Put \(\alpha=\lambda/(\lambda+\tau)\). Starting at the model-free
state \(i=0\), the probability of reaching \(K_0\) in one trial before turnover is \(p=\alpha^3\), and the mean duration of a
trial is
\[
 t_{\rm trial}=\frac1\lambda+
                 \frac{1+\alpha+\alpha^2}{\lambda+\tau}.
\]
Consequently activation occurs almost surely with
\begin{equation}
 \mathbb E_0 T_K=\frac{t_{\rm trial}}{\alpha^3}<\infty.
 \label{eq:three-contact-activation-time}
\end{equation}
Let \(S\) be completion of the first full, funded
update--readout--use--recharge cycle. Then
\begin{equation}
 \mathbb E_0 S=\frac{t_{\rm trial}}{\alpha^3}
                +\frac4\kappa,
 \qquad
 \Pr_{K_0}\{S-T_K\le h\}
 =1-e^{-\kappa h}\sum_{j=0}^{3}
                   \frac{(\kappa h)^j}{j!}>0
 \quad(h>0).
 \label{eq:three-contact-operational-time}
\end{equation}
The cycles recur infinitely often almost surely. A direct ligand and
integrity reflex could choose the same safe route with less work.
This construction proves physical accessibility and funded operation,
not necessity or selective superiority of an explicit model.
\end{prop}
\begin{proof}\label{loc:core-physical-8151}
State \(0\) reaches \(1\) after mean time \(1/\lambda\). At each
of states \(1,2,3\), an independent exponential race advances with
probability \(\alpha\) or resets with probability \(1-\alpha\).
The mean holding time is \(1/(\lambda+\tau)\). Multiplying the three
advance probabilities gives \(p=\alpha^3\), and summing the holding
times weighted by probabilities of reaching each stage gives
\(t_{\rm trial}\). Nonselective return to state \(0\) starts a fresh
trial by the strong Markov property. Trial \(j+1\) is entered with probability \((1-p)^j\) and contributes \((1-p)^j t_{\rm trial}\) in expectation. The first quantity tends to zero, proving almost-sure activation. Summing the latter by Tonelli gives \eqref{eq:three-contact-activation-time}.

After energising, each of the four stage waiting times is exponential
with rate \(\kappa\), so their sum has an Erlang distribution of order four. Its mean
and distribution give \eqref{eq:three-contact-operational-time}.
The listed reserve transactions give \(4\to3\to2\to1\to4\) on
every actual cycle, while the host's ordinary core remains funded.
Integrating the waiting-time densities, each of mass one, in
the fork's readout gives \eqref{eq:three-contact-joint-law}.
The two equal packet weights remain on a valid route and the
failure atom remains on the other. The validity bits alone would contain
no specification of these weights or rates. The selective line and
connector interventions change the gate at fixed plant state, as
required. Under the actual line values the route is always compatible,
so all recurring states remain live and the same lineage runs infinitely
many cycles.
\end{proof}

\begin{remark}[Scope of the three-contact construction]\label{loc:core-physical-8177}
The three contact types, their local coupling table, and the viable
host core are stipulated chemical possibilities and must be measured
or synthesised for any real application. Energy flow alone does not imply these chemical possibilities. Given them, we can compute the probabilities and timing of the local, funded reactions that drive assembly and operation. The construction requires no general-purpose logic grammar, external assembler, target-aware reset or initially active model.
The example's indefinite persistence relies on a support-closed host
and full funding of idle costs. Adding uncompensated leakage or a lethal shock changes the conclusion and can be evaluated with the same
generator and episode framework.
\end{remark}

\begin{cor}[From continuous chemistry to model operation]\label{loc:core-physical-8191}
\label{cor:continuous-full-chain}
Let entry into the designated revisable core satisfy Theorem~\ref{thm:continuous-birth}, with
\(H_C(t)=\Pr_{x_0}\{T_C\le t,T_C<T_D\}\). From core entry use
Theorem~\ref{thm:hybrid-model-onset}, with \(K\) the certified
model-capable set. Suppose every reached \(y\in K\) has episode
probability \(r_h(y)\ge r>0\). With that theorem's
\(L=\Delta+\delta\), \(p\), and \(d_*\), for every integer \(n\ge1\),
\[
 \Pr_{x_0}\{\text{an executed model episode is witnessed by }
          t+nL+h\}
 \ge H_C(t)\,r\,\frac{p}{p+d_*}
      \bigl[1-(1-p-d_*)^n\bigr].
\]
Condition at the attained pre-failure entry into \(C\), of mass \(H_C(t)\) by time \(t\), and count a subsequent activation within \(nL\) followed by its episode. This is the lower-bound argument of \eqref{eq:full-chain-episode-bound} applied to successive stops. Equation~\eqref{eq:hybrid-onset-finite-time} gives the activation bound at each entry. The conditional factor \(r\) bounds the chance of execution from below.
Under Proposition~\ref{prop:origin-cycle-rate} the lineage and apparatus
persist in \(K\) and execute repeated cycles. A phenomenal conclusion still
requires the independent bridge on the completed pointed processes.
\end{cor}

\begin{remark}[Predictive states, reflexes and lookup tables]\label{loc:core-physical-8213}
The exact graph and time laws establish physical accessibility and
operation of an intervention-certified architecture. They do not prove
that every chemistry has the needed local reactions or that formation
is fast. The predictive-state theorems establish a different necessity:
competence on the stated complete counterfactual comparison family
requires enough distinguishable material decision states. A low-cost ligand reflex can remain optimal in a simpler niche, and a policy-only
history lookup can duplicate any fixed finite external trace. Neither
behavioural fact decides whether the internal operations of Definition~\ref{def:physical-self-model} actually occur. A table that physically
updates, reads, and causally uses the required joint laws qualifies as
an implicit model when the own-state connector and other physical requirements are met. Syntax alone is not the criterion.
\end{remark}

\section{Implementing the decision and testing its causal role}\label{ext:9894}

Consider a finite state space, a finite nonempty action set \(A\), a finite observation alphabet \(O\) and a finite horizon \(H\). Use the controlled Markov law of the same continuing lineage, including any clock or memory required for its conditional observation and transition probabilities. Given a belief \(b\) about the current state, let \(V_h(b)\) be the largest probability of survival through the next \(h\) steps. Enumerating belief updates and action-conditioned futures in \eqref{eq:selfmodel} gives the recursion
\begin{equation}
 V_{h+1}(b)=\max_{a\in A}\sum_{o\in O}
       \Prb(o,\Ssafe\mid b,a)\,V_h(b^+_{a,o}),
 \qquad V_0\equiv1,
 \label{eq:bellman}
\end{equation}
where \(\Prb(o,\Ssafe\mid b,a)\) is the joint probability of observing \(o\) and surviving the step, and \(b^+_{a,o}\) is the posterior over the continuing system's state after action \(a\), observation \(o\), and survival. Zero-probability branches contribute zero. If the same physical lineage is not represented in \(b\), the recursion can optimise the wrong system's future. Equation~\eqref{eq:bellman} is a constructive finite computation, not a training procedure.

\begin{prop}[Finite implementability of the functional controller]\label{loc:core-physical-8239}
For finite state, action and observation spaces and finite horizon $H$, rational kernels and a rational initial belief permit exact finite arithmetic for the Bayesian continuation law and a viability-maximising rule. With arbitrary real inputs, the recursion still gives the mathematical optimum. A rational kernel alone cannot make an arbitrary prior computable, as an identity transition without observations shows.
\end{prop}
\begin{proof}\label{loc:core-physical-8242}
There are finitely many action--observation histories of length at most \(H\). Bayes' rule computes a rational posterior at each history with positive joint probability of the observations and survival. Assign any fixed action to unused histories. Backward evaluation of \eqref{eq:bellman} computes rational continuation values and selects an action at every history. Every step terminates because the tree is finite. At each node the sum using optimal continuing policies bounds the value of every policy taking the given action. Choosing those continuations and a maximising root action attains the optimum even for real inputs.
\end{proof}

\begin{thm}[Causal self-index intervention]\label{loc:core-physical-8246}
\label{thm:self-swap}
In the three-configuration system of Section~\ref{ext:12012} with regime \(z=2\), let physical systems \(A\) and \(B\) have states \((e,q,c)_A=(6,2,0)\) and \((e,q,c)_B=(7,1,0)\). Each controller evaluates the route conditions \eqref{eq:direct}--\eqref{eq:indirect} exactly on its internal focal-state record and chooses the route predicted to preserve its lineage. An unaffordable shortcut is blocked and the controller holds for that operation, without immediate replanning. With correct self-indices, both survive indefinitely. Under an intervention that swaps only the two internal vectors of predicted route viability, while leaving physical states, regime, and diagnostic observations unchanged, both choose a lethal route. Swapping the internal focal-state records before the same causal prediction has the same effect.
\end{thm}
\begin{proof}\label{loc:core-physical-8250}
Equations \eqref{eq:direct}--\eqref{eq:indirect} give the predicted viability vectors, ordered as (direct, indirect), as \(V_A=(0,1)\) and \(V_B=(1,0)\). Correctly indexed controllers select the indirect route for \(A\) and the direct route for \(B\). Both reach \((e,q,c)=(3,2,2)\) and can then maintain the match indefinitely. Swapping the vectors makes \(A\) select the direct route, whose cost would exhaust its six-unit reserve. The request is blocked. A mismatched hold leaves at most five work units and one integrity unit, so neither route remains feasible. The swap also makes \(B\) select the indirect route, whose first mismatched operation removes its sole integrity unit. Both fail. Swapping the focal-state records makes the same predictions and choices. The intervention leaves the environmental regime and the predecision sensory evidence fixed.
\end{proof}

All three diagnostic pairs compatible with regime $2$ give the same comparison. Holding the actuator and energy account fixed is essential to attributing the difference to the register.

The intervention distinguishes the routes at \(\mu=0\). At shortcut cost \(6\) and \(\mu=1\), the direct and indirect routes have the same reserve threshold, \(e_0\geq8\). No reserve level then permits the indirect route alone. The next theorem gives a shortcut cost for which the intervention distinguishes the routes even when the system pays for the model.

\begin{thm}[Self-index intervention with explicit work and material costs]\label{loc:core-physical-8258}
\label{thm:funded-self-swap}
The \(0\leftrightarrow2\) shortcut has revision cost \(6\) in the conserved-token network and \(7\) in the variant considered here. This is the only change to the network of Proposition~\ref{prop:token-lift}. As in Theorem~\ref{thm:self-swap}, the controller follows its register and holds for one operation without replanning if the shortcut is blocked. Let a finite action-conditioned continuation register, including two route-viability bits, cost \(\mu=1\) work unit to write before the first operation and one further unit to maintain per later operation. With regime \(z=2\), take \((e,q,c)_A=(8,2,0)\) and \((e,q,c)_B=(9,1,0)\). Their correct route-viability registers, ordered as (direct, indirect), are \(V_A=(0,1)\) and \(V_B=(1,0)\). Both lineages survive indefinitely when each acts on its own register. Swapping only the stored registers or the focal-state records from which they are written, at unchanged physical plant states and observations, causes both lineages to fail. For the modified network's immediately matching policy with four units of damage to integrity between epochs, every infinite regime sequence is survivable from \((12,1)\) if and only if the epoch length satisfies \(H\geq7\).
\end{thm}
\begin{proof}\label{loc:core-physical-8262}
By Theorem~\ref{thm:funded-path}, a direct \(0\to2\) route requires \(e_0>7+1=8\) and \(q_0>0\). The indirect route requires \(e_0>4+1+2=7\) and \(q_0>1\). Thus \(A\) can take only the indirect route and \(B\) only the direct route. A correct register selects those routes. Writing the model consumes one reserve unit and produces one unit of waste. Each later model use does the same. Each compatible operation supplies two reserve units before the cap is applied, so after reaching configuration \(2\) both routes remain indefinitely viable. Swapping the two registers makes \(A\) request the unaffordable seven-unit shortcut after its one-unit model debit. Holding through the resulting mismatched operation leaves too little reserve for a direct route and only one active site for the indirect route. The swap makes \(B\) take the indirect route, whose first mismatched operation destroys its sole active site. Recomputing each register from the other system's focal-state record has the same effect. All executed material steps retain the invariant \eqref{eq:token-invariant}.

For recurrence, the most expensive immediate change costs \(7\), while each matched period restores \(2-\mu=1\) net work unit. If \(H\geq7\), starting an epoch at full reserve makes every direct change safe, and the matched periods refill the reserve to its cap. Repair followed by the four-unit insult leaves positive integrity. This gives an invariant set by induction. If \(H<7\), alternate regimes \(0,2,0,2,\ldots\). Each change consumes \(7\) units and each epoch replaces fewer than \(7\), so the finite reserve eventually prevents the next correct revision. The immediately matching policy therefore cannot survive every infinite sequence.
\end{proof}

This experiment identifies the causal effect of the funded register's contents within the specified automaton. It does not establish subjective experience.

\subsection{Distinguishing two stocks under a change of demand}\label{sec:comparison}\label{ext:9943}

\begin{prop}[Identical present maintenance with different capacities for transition]\label{loc:core-physical-8272}
\label{prop:separation}
Consider two systems in the regular class with \(E=12\), \(\mathbf Q=(6,6)\), \(\mathbf U=(5,5)\), \(H=4\), \(g=2\), \(\mu=1\), \(\rho=4\), \(\mathbf a=(1,1)\), \(\mathbf d=(4,4)\), \(\mathbf r=(1,1)\), and the same external packet \(F=7\). Both start in the same core state. System \(R\) regenerates revision capacity at \(\mathbf b=(1,1)\). System \(P\) has only the preloaded stock, \(\mathbf b=(0,0)\). For a constant matching regime, their work, maintenance and revision stocks, configuration, fuel intake, waste output, and present compatible behaviour coincide at every epoch boundary. Under alternating regimes, \(R\) persists indefinitely, while \(P\) can complete exactly five required revisions and cannot complete a sixth.
\end{prop}
\begin{proof}\label{loc:core-physical-8276}
In a constant matching regime no revision component is consumed, so \(\mathbf u=\mathbf U\) in both systems. Regeneration is capped and adds nothing. Each epoch accepts four packets and returns the same stocks. By \eqref{eq:general-ledger} the waste increment in either system is \(4F=28\), whether the unused packet units are assigned to capped regeneration or exported directly. Induction gives the first assertion. Under alternation, \(4(g-\mu)=4=\rho\), \(4\mathbf a=\mathbf d\), and \(4\mathbf b\geq\mathbf r\) only in \(R\), which satisfies Theorem~\ref{thm:renewable}. In \(P\), each switch decreases both components of \(\mathbf u\) by one. The initial five units permit five switches, after which the required reaction is disabled. Corollary~\ref{cor:reviser} proves the bound independently of the finite simulation.
\end{proof}

The proposition separates the theory from a \emph{static} account that observes only present maintenance or viability. This leaves open how AFM, VCM or organisational closure would represent revision stocks and their replenishment. The discriminating question is whether a candidate account predicts this exact intervention and threshold from its own stated dynamics, at fixed fuel, present behaviour, and ordinary repair. A second intervention varies the model work \(\mu\). Under compulsory alternation, even a perfectly accurate self-model cannot sustain indefinite operation when \(H(g-\mu)<\rho\). A third selectively changes the model's focal lineage record while leaving plant state and observations fixed. The path theorems predict a route reversal only when that record causally participates. These are formal consequences of the present theory. Their applicability to real systems must be tested separately.

\section{Target-formation times and renewed continuity in countable reaction networks}\label{ext:10009}
\label{sec:countable-birth}

The probability of entering a revisable organisation can also be characterised exactly in countably infinite networks. In particular, even a fixed
finite list of chemical species has a countably infinite state space when
molecule counts are unbounded. Let \(\mathcal X\) be a countable operational
state space. A state may contain unbounded species counts, local spatial
occupancies, stored usable work, active maintenance and reviser stocks,
material constraints, the current environmental regime, and lineage-colour
marks on active components needed to decide whether the same focal
organisation has a surviving causal descendant. We identify states that differ only by a permutation of the names of otherwise identical marked components, so a repaired
apparatus can return to the same operational state while keeping its
material ancestry. Cumulative fuel
imports and waste exports are recorded as additive reaction counters. They
need not be part of the operational state. For reaction channel \(j\), let
\(\nu_j\) be its stoichiometric update and \(\alpha_j(x)\) its physically
enabled propensity. The intrinsic generator is
\begin{equation}
 (\mathcal Q f)(x)
 =\sum_j\alpha_j(x)\bigl[f(x+\nu_j)-f(x)\bigr],
 \qquad \lambda(x)=\sum_j\alpha_j(x)<\infty.
 \label{eq:countable-generator}
\end{equation}
Assume the induced continuous-time Markov chain is nonexplosive. Every
revision, repair, and model update is a reaction in \eqref{eq:countable-generator}
with its work and material costs included. An unassembled optimiser is not
among the channels. Let \(D\) include irreversible dispersal or termination
of the focal material lineage, and let \(\mathcal V\) be the physically
calibrated post-assembly viability region. Passive precursors need not lie
in \(\mathcal V\). Let \(B\subseteq\mathcal X\setminus D\) be any
target organisation defined from the physical work ledger and reaction
topology, and let \(x_0\notin B\cup D\) have no active maintenance, reviser,
route, or model. Put \(\tau_A=\inf\{t\geq0:X_t\in A\}\). The theorem does not
assume a route from \(x_0\) to \(B\).

\begin{thm}[Reaction-derived target-formation probability and time]\label{loc:core-physical-8319}
\label{thm:countable-birth}
Let \(F_1\subset F_2\subset\cdots\) be finite subsets of
\(\mathcal X\setminus D\) containing \(x_0\) and exhausting that set. Set
\(A_m=F_m\setminus B\). On \(A_m\), let \(Q_m\) be the subgenerator that
retains the original diagonal exit rates, so a jump to
\(B\cup D\cup(\mathcal X\setminus F_m)\) kills the restricted process, and
put \(b_m(x)=\sum_{y\in B\cap F_m}\mathcal Q(x,y)\). Then the finite
matrix quantities
\begin{equation}
 H_m(t)=\mathbf e_{x_0}^{\mathsf T}
       \int_0^t e^{Q_m s}b_m\,ds,
 \qquad h_m=\lim_{t\to\infty}H_m(t)
 \label{eq:countable-birth-exhaustion}
\end{equation}
increase to the actual formation distribution and probability:
\begin{equation}
 H_m(t)\uparrow\Pr_{x_0}(\tau_B\le t,\tau_B<\tau_D),\qquad
 h_m\uparrow h=\Pr_{x_0}(\tau_B<\tau_D).
 \label{eq:countable-birth-limit}
\end{equation}
If \(h>0\), the conditional mean formation time is given, possibly as
\(+\infty\), by
\begin{equation}
 \E_{x_0}[\tau_B\mid\tau_B<\tau_D]
 =\frac{1}{h}\lim_{m\to\infty}
  \mathbf e_{x_0}^{\mathsf T}
  \int_0^\infty t e^{Q_m t}b_m\,dt.
 \label{eq:countable-birth-time}
\end{equation}
Let \(R_0=\{x_0\}\) and form the \emph{pre-failure} reaction
closure
\(R_{k+1}=R_k\cup\{x+\nu_j\in\mathcal X\setminus D:
x\in R_k,\alpha_j(x)>0\}\).
Then \(h>0\) if and only if \(B\cap\bigcup_{k\geq0}R_k\ne\varnothing\).
For any path of state-changing reactions in this closure,
\(x_0\to x_1\to\cdots\to x_k\in B\), with no earlier point in \(B\cup D\),
let \(a_i=\mathcal Q(x_{i-1},x_i)>0\) and
\(\Lambda=\max_{0\le i<k}\lambda(x_i)\). For every \(T>0\),
\begin{equation}
 \Pr_{x_0}(\tau_B\le T,\tau_B<\tau_D)
 \ge e^{-\Lambda T}\frac{T^k}{k!}\prod_{i=1}^k a_i>0.
 \label{eq:countable-path-time-bound}
\end{equation}
Thus \eqref{eq:countable-birth-exhaustion} gives convergent estimates of the probability and timing of target entry from reaction laws. A finite path to the target found by the closure gives a certified finite-time lower bound.
\end{thm}
\begin{proof}\label{loc:core-physical-8367}
In the finite restriction, the probability row vector on non-target states
at time \(t\) is \(\mathbf e_{x_0}^{\mathsf T}e^{Q_m t}\). Its instantaneous
flux into \(B\cap F_m\) is its product with \(b_m\), proving
\eqref{eq:countable-birth-exhaustion}. An event counted for \(F_m\) is
also counted for \(F_{m+1}\). Conversely, nonexplosion implies that a path
which reaches \(B\) at a finite time has made finitely many jumps and has
visited finitely many states before that hit. It is therefore counted in
some \(F_m\). Monotone convergence proves both limits in
\eqref{eq:countable-birth-limit}. Applying it to \(\tau_B\) on the same
increasing events proves \eqref{eq:countable-birth-time}.

Almost surely, every realised finite jump sequence before failure uses positive-rate
channels, so a hit of \(B\) before \(D\) implies a finite path in
\(\bigcup_kR_k\). Conversely, a finite positive-rate path in this
pre-failure closure has positive probability of occurring before any
competing jump. Its target therefore has positive hitting probability.
For the quantitative bound, integrate the density of the specified first
\(k\) jumps over \(0<t_1<\cdots<t_k<T\). The product of its transition
rates is \(\prod_i a_i\), while all pre-target holding factors together
are at least \(e^{-\Lambda T}\). The time simplex has volume
\(T^k/k!\), giving \eqref{eq:countable-path-time-bound}. The closure uses only the supplied reactions. If it stabilises without reaching the target, no such path exists. Effective search also requires an effective enumeration of positive-rate edges and tests for target and failure membership.
\end{proof}

When the closure is infinite, any successful finite path appears after finitely many iterations. An unsuccessful search at a fixed depth cannot exclude target formation. An invariant face disjoint from the target can rule it out.

\begin{prop}[An invariant face that prevents formation]\label{loc:core-physical-8398}
\label{prop:countable-no-seed}
Let \(J\) be a set of endogenous component species absent at \(x_0\).
Suppose that, whenever all counts \(x_j\) for \(j\in J\) are zero, every
reaction that would make any of those counts positive has zero propensity.
Then the face \(\{x:x_j=0\text{ for all }j\in J\}\) is invariant. If every
state in \(B\) requires a positive count of some species in \(J\), then
\(h=0\) at every fuel flux preserving the zero-propensity condition. Under mass-action kinetics, a
sufficient stoichiometric check is that every reaction producing a species
in \(J\) requires at least one reactant in \(J\).
\end{prop}
\begin{proof}\label{loc:core-physical-8409}
At a state in the zero face, a jump that leaves the face has zero rate.
Induction over jump number confines the process to the face, and
nonexplosion extends this to every finite time. The target \(B\) is
disjoint from that face, so it is never hit. The mass-action condition
sets the propensity of each face-leaving reaction to zero because its
required reactant is absent.
\end{proof}

The formation probability and time need not be controlled by one universal
constant. For the one-channel network \(x_0\xrightarrow{\varepsilon}B\)
with no dispersal, \(h=1\) but
\(\E\tau_B=1/\varepsilon\), arbitrarily long as
\(\varepsilon\downarrow0\). If dispersal competes at rate \(\omega\),
then \(h=\varepsilon/(\varepsilon+\omega)\). A useful quantitative
statement therefore needs rates or a regenerative structure, not merely a
topological possibility.

\begin{cor}[A generator certificate for mean formation time]\label{loc:core-physical-8427}
\label{cor:countable-birth-drift}
Suppose a nonnegative function \(W\) in the stopped generator's domain
satisfies \((\mathcal QW)(x)\le-c<0\) for every state reachable from
\(x_0\) before the first hit of \(B\cup D\), and the stopped Dynkin
identity is integrable. Then
\begin{equation}
 \E_{x_0}\tau_{B\cup D}\le\frac{W(x_0)}{c},\qquad
 \E_{x_0}[\tau_B\mid\tau_B<\tau_D]
 \le\frac{W(x_0)}{c h}\quad(h>0).
 \label{eq:countable-birth-drift-time}
\end{equation}
The formation probability \(h\) is still computed from
\eqref{eq:countable-birth-limit}. Negative drift alone does not ensure
that the terminal event is target entry rather than dispersal.
\end{cor}
\begin{proof}\label{loc:core-physical-8443}
Stop Dynkin's identity at \(t\wedge\tau_{B\cup D}\):
\(0\le\E W(X_{t\wedge\tau})
\le W(x_0)-c\E[t\wedge\tau]\).
Let \(t\to\infty\) by monotone convergence. On successful target-entry paths,
\(\tau_{B\cup D}=\tau_B\), so
\(h\E[\tau_B\mid\tau_B<\tau_D]
\le\E\tau_{B\cup D}\).
\end{proof}

\begin{prop}[Repeated-assembly probability and timescale]\label{loc:core-physical-8453}
\label{prop:countable-attempts}
Let the passive precursor return, while it has neither assembled \(B\)
nor dispersed into \(D\), to a nonselective assembly basin \(A\) disjoint from \(B\cup D\).
Starting at each successive visit to \(A\), let one physical excursion end
at its next return to \(A\) \emph{after at least one reaction jump}, or
at its first hit of \(B\cup D\). Suppose,
conditional on every prior history and the current basin state, the
excursion hits \(B\) with probability at least \(b>0\), hits \(D\) with
probability bounded above by a number \(0\le d\le1\), and has mean duration at most
\(M<\infty\) including the initial holding time.
Then, starting in \(A\),
\begin{equation}
 \Pr(\tau_B<\tau_D)\ge\max\{b,b/(b+d)\},\qquad
 \E[\tau_{B\cup D}]\le\frac{M}{b}.
 \label{eq:countable-attempts}
\end{equation}
The lower bound \(b\) may be certified by minimising the bound in \eqref{eq:countable-path-time-bound} over a finite basin \(A\), using
paths that reach \(B\) before returning to \(A\). The mean-excursion
condition may be verified by a drift estimate for the reaction generator.
Ordinary chemical turnover returns the system to \(A\) without a reset or selector that recognises the target.
\end{prop}
\begin{proof}\label{loc:core-physical-8477}
Let \(I_n\) indicate that the \(n\)th excursion begins before absorption.
The conditional probability of a further excursion is at most \(1-b\),
so \(\E\sum_{n\ge0}I_n\le1/b\) and absorption occurs almost surely.
Writing \(P_B\) and \(P_D\) for the probabilities of the two terminal
outcomes, conditioning at each excursion start gives
\(P_B\ge b\E\sum I_n\) and
\(P_D\le d\E\sum I_n\). Hence \(P_D\le(d/b)P_B\), and
\(P_B+P_D=1\) yields the probability bound. The conditional mean-duration
bound and Tonelli's theorem give
\(\E\tau_{B\cup D}\le M\E\sum I_n\le M/b\).
The first excursion already gives the lower bound $b$. With success probability $b$, dispersal probability $\min(d,1-b)$ and the remaining probability of return, successive identical trials attain the displayed maximum. With no dispersal and mean trial length $M$ the time bound is sharp as well.
\end{proof}

Once the process enters the target, what permits it to persist through arbitrarily many environmental switches? The next theorem gives a sufficient condition for countable networks, including those with unbounded stocks of precursors or repair materials. The environmental regime and all material gate configurations are
coordinates of \(x\). Switching and revision are actual reaction channels.

\begin{thm}[Renewable continuity in a countable communicating class]\label{loc:core-physical-8497}
\label{thm:countable-renewal}
Let \(C\subseteq\mathcal V\setminus D\) be a closed communicating class of
the intrinsic generator \(\mathcal Q\). Its reachability from \(x_0\)
is determined from the reaction law, not assumed. Assume \(C\) is
irreducible and that a nonnegative function
\(V:C\to\mathbb R\), a nonempty finite set \(F\subset C\), and constants
\(\epsilon,b>0\) obey
\begin{equation}
 (\mathcal QV)(x)\le-\epsilon+b\mathbf1_F(x),
 \qquad x\in C,
 \label{eq:countable-drift}
\end{equation}
with \(0<\lambda(x)<\infty\) on \(F\), \(\mathcal QV\) well defined and
\(\sum_{y\ne x}\mathcal Q(x,y)V(y)<\infty\) at each state of the finite
set \(F\). Suppose some \(x_*\in C\) has a
finite positive-rate cycle of marked events of \(\mathcal Q\) returning to the same
operational state, with endogenous repair, revision and regeneration. Its reaction labels include a fuel-paid repair of a
damaged indispensable component, a work-paid change of a material
constraint that changes fuel transduction or repair rates, regeneration
of the revision component consumed in that change, and at least one
environmental change. Imported fuel and exported waste appear in its
additive physical ledger. Then:
\begin{enumerate}
\item The intrinsic reaction process on \(C\) has a unique stationary
law \(\pi\). From every state of \(C\) it remains materially viable,
visits every state of the witness cycle infinitely often, and executes
the entire paid cycle infinitely often almost surely.
\item Starting from the all-inactive, model-free \(x_0\), the probability
of entering this indefinitely self-revising class is
\(h_C=\Pr_{x_0}(\tau_C<\tau_D)\), computed by
\eqref{eq:countable-birth-exhaustion} with \(B=C\), and
\(h_C>0\) exactly when the reaction closure from \(x_0\) meets \(C\).
Its formation-time
distribution and conditional mean are given by
\eqref{eq:countable-birth-limit}--\eqref{eq:countable-birth-time}.
\item If the work, reviser-stock, and maintenance-stock coordinates lie in
the domain of the stationary generator and their acquisition, use,
regeneration, damage, leakage, and cap-spill
fluxes are integrable, their stationary rates satisfy
\begin{equation}
\begin{gathered} \overline G=\overline W_{\rm rev}+\overline W_{\rm run}
  +\overline W_{\rm model}+\overline W_{\rm repair}
  +\overline W_{\rm assemble}+\overline W_{\rm loss}
  +\overline\Sigma_e,
\\
 \overline B_j=\overline R_j+\overline D_j
  +\overline\Sigma_{u_j},
 \qquad
 \overline A_i=\overline D_i^{(q)}+\overline\Sigma_{q_i}.\end{gathered}
 \label{eq:countable-renewal-balance}
\end{equation}
Here \(G\) is the gross work-equivalent delivered into the internal
budget after immediate external waste export. \(W_{\rm repair}\) and
\(W_{\rm assemble}\) include fuel-paid work used directly before storage,
and \(W_{\rm loss}\) excludes the separately recorded cap spill.
The term \(D_j\) records other causes of reviser inactivation as in
\eqref{eq:physical-reviser-ledger}. \(A_i,D_i^{(q)}\) denote ordinary
maintenance restoration and damage.
In particular, a component consumed by revisions at a positive stationary rate must be regenerated at a positive stationary rate. The same relation
holds for ordinary maintenance repair and damage.
\end{enumerate}
The stationary conditions give necessary resource balances. The stronger conclusion of pathwise persistence also uses closedness, recurrence and the physical witness.
\end{thm}
\begin{proof}\label{loc:core-physical-8564}
Because \(C\) is closed and disjoint from \(D\), entry into \(C\)
prevents dispersal. Stop on entering \(F\), leaving a finite truncation, or reaching time \(t\), whichever comes first. The finite pre-stop block has integrable exit values since \(\lambda(x)V(x)<\infty\) and the upper drift bound imply finite outgoing \(V\)-moments. Thus the stopped generator identity and nonnegativity give expected stopped time at most \(V(x)/\epsilon\) outside \(F\). Exhaust the class and then send \(t\) to infinity, using nonexplosion and monotone convergence to obtain \(\E_x\tau_F\le V(x)/\epsilon\). From \(F\), the first marked jump has finite mean waiting time and finite expected destination value, so the subsequent return bound is uniform on the finite set. Splitting positive-rate paths at visits to \(F\) gives an irreducible finite return chain. From each return state a finite path leads to any fixed \(o\in F\), giving a uniform positive probability of reaching \(o\) within a bounded number of returns. A geometric bound on the number of returns and the uniform conditional duration estimate give finite mean return time to \(o\) after at least one jump. This proves positive recurrence and uniqueness of the stationary law by the irreducible chain theorem. In a singleton class the stationary law is the point mass and returns may be counted at self marks. Every \(x\in C\), in particular \(x_*\), is visited infinitely
often almost surely. At each visit to \(x_*\), the conditional probability
that the next prescribed finite sequence of reaction jumps follows the
witness cycle is a fixed \(p_*>0\). Strong Markov conditioning bounds the
probability of no successful cycle in \(N\) nonoverlapping attempts by
\((1-p_*)^N\). Applying the same argument after any attempt proves
infinitely many complete cycles almost surely. This includes repeated
environmental changes and paid restoration of revision capacity.

Theorem~\ref{thm:countable-birth} makes \(h_C>0\) equivalent to
generator-derived reachability and calculates its time law.
For the balance, stationarity makes the mean drift of every integrable
resource coordinate zero. Apply this to the work and reviser ledgers and
rearrange their nonnegative transaction terms, giving
\eqref{eq:countable-renewal-balance}. A positive-rate witness reaction
from a state of positive stationary mass gives positive stationary
revision consumption. Its regeneration rate must therefore also be
positive.
\end{proof}

If a state-independent catastrophic dispersal channel of rate
\(\kappa>0\) is added to every viable state, no such safe closed class
survives. Conditional on the reaction path without catastrophic dispersal, the probability of
avoiding the independent catastrophe through time \(t\) is
\(e^{-\kappa t}\). Hence indefinite survival has probability zero while
the local self-revision witness and potentially many finite cycles remain.
If the recurrent process without catastrophic dispersal starts in its stationary law and has
stationary revision-event rate \(r_{\rm rev}\), then Tonelli's theorem
gives an expected count of \(r_{\rm rev}/\kappa\) revisions before the independent
catastrophe. The expected number of revisions thus quantifies renewal over a finite lifetime. Basal living status does not require indefinite survival. For finite autonomous networks, the recurrent-class mechanism is consistent with the criterion for a support-closed safe set in Theorem~\ref{thm:stochastic-kernel}. The countable result adds exact formation-time limits and a recurrence criterion for unbounded reaction and spatial state classes.

\begin{prop}[Positive survival probability without a closed safe set]\label{loc:core-physical-8610}
\label{prop:countable-kernel-limit}
On the state space \(\{0,1,2,\ldots\}\), let \(0\) be the absorbing failure state. For
every \(n\ge1\), the jumps \(n\to n+1\) and \(n\to n-1\) have constant rates.
The upward rate satisfies \(\lambda>\mu>0\), where \(\mu\) is the downward rate. Starting at \(n\),
\begin{equation}
 \Pr_n(\tau_0=\infty)=1-(\mu/\lambda)^n>0.
 \label{eq:countable-escape}
\end{equation}
Yet this network has no nonempty support-closed safe set in
\(\{1,2,\ldots\}\). In a countable network, survival forever can therefore have positive probability even when no safe recurrent class is reachable. Theorem~\ref{thm:countable-renewal} gives a sufficient condition for repeated resource renewal. It does not extend the finite-state equivalence to all countable networks.
\end{prop}
\begin{proof}\label{loc:core-physical-8626}
Let \(r=\mu/\lambda<1\). The function \(r^n\) is harmonic at every
\(n\ge1\) and has boundary value \(1\) at \(0\). For \(N>n\), the embedded walk hits \(\{0,N\}\) almost surely since \(N\) successive downward choices have a fixed positive probability. Bounded stopping of the harmonic process gives
\(\Pr_n(\tau_0<\tau_N)=(r^n-r^N)/(1-r^N)\). These events increase to a finite hit of zero by nonexplosion. Taking \(N\to\infty\) gives
\(\Pr_n(\tau_0<\infty)=r^n\), proving \eqref{eq:countable-escape}.
Every nonempty subset of positive integers has a least element \(m\),
and the positive-rate downward jump from \(m\) leaves that subset.
No such subset is support closed.
\end{proof}

\paragraph{A model-free precursor with unbounded stocks.}
The following reaction system illustrates the countable-state theorem. Let
\(P_n\) denote a passive state with \(n\ge0\) units of an ambient
precursor and no active machinery or model. Precursor immigration
\(P_n\to P_{n+1}\) has rate \(a>0\), washout
\(P_n\to P_{n-1}\) rate \(bn\) for \(b>0\) and \(n\ge1\), and irreversible
dispersal rate \(\omega>0\) before completion. At \(P_0\) only
immigration and dispersal are enabled. The environmental regime remains
\(z=0\) throughout assembly. There are \(m\ge3\)
initially inactive material sites \(I_i\), including a harvester \(s\),
reviser \(r\), and repairable maintenance component \(q\). No routing
coupler is installed and stored work is zero. A basal, fuel-paid seed
reaction binds one ambient precursor as a ligand to the inactive
harvester site and activates \(A_s\) at rate \(\kappa n\), with \(\kappa>0\). Track the bound ligand separately from the free count \(n\) until its export at deactivation or route installation. A catalytic reactivation uses the pre-existing site and need not bind another ligand. For each edge \(i\to j\) of a fixed strongly connected
catalytic graph, \(A_i+I_j+\mathsf F\to A_i+A_j+W\) occurs at rate
\(\lambda>0\) when its reactants are present and no route coupler has
yet been installed. Here the fuel packet powers a modification of the
pre-existing site \(I_j\). It need not supply an additional precursor.
Choose an out-tree from \(s\) that activates all other sites. The active
\(A_r\) then installs physical route \(c_0\) at rate \(\sigma>0\),
enabled only after all sites are active. Installation blocks the basal
and catalytic activation channels. Under the installed route, with all
sites still active and environment \(z=0\), \(A_s\) accepts two further
fuel packets at rate \(\chi>0\) per charge to fill a two-unit work store.
Charging is enabled only while \(e<2\). Its final reaction enters phase
\(0\) of the mature cycle. Each activation, route installation, or charge accepts a
fuel packet of two work-equivalent units, stores one unit in its new
active site, coupler, or reserve, and exports one unit as waste.
Decay before completion returns one active site to its inactive form
and exports that unit as waste. Thus, with \(f_a,f_m,w\) the cumulative
assembly packets, later mature packets, and exported waste,
\begin{equation}
 e+\sum_i\mathbf1_{A_i}+\mathbf1_{c\ne\bot}+w-2f_a-4f_m
 =\text{constant}
 \label{eq:countable-example-ledger}
\end{equation}
for every stated machine reaction. Separate precursor import, binding,
and washout stoichiometries conserve material across the open boundary.
Active sites may decay at rate \(\delta\) before route installation.
The installed route physically protects them thereafter in this
idealised example. The resulting material state is phase \(0\) of
\(C=\{0,1,2,3,4,5\}\times\mathbb N_0\). Entry into \(C\) is the
last ordinary charging reaction, not a one-step creation of an entire
apparatus. Deliberate revision-associated damage remains repairable.
In this example, the measured viable region includes all six phases:
the harvester and lineage-bearing scaffold remain active, the reserve remains
positive, and a matched fuel-paid restoration reaction is available even
in the two phases awaiting restoration with \(u=q=0\). Here \(q\) is indispensable
for repeated operation but may be briefly disabled while the separate
harvester restores it. Its temporary zero count is not defined as
irreversible lineage failure. No external target-aware selector, active
component, route, or model is present at \(P_0\). The completion-sensitive
installation guard is a specified molecular reaction condition.

Within \(C\), all precompletion activation, installation, and charging
channels are disabled by their material guards. The only apparatus
channels are the six mature transitions specified below, each enabled
only in its displayed source phase. Thus \(C\) is genuinely closed.
Independently of the apparatus, precursor molecules enter at rate \(a\) and wash out at total rate \(bn\). The six apparatus phases form a
directed cycle at a common positive rate \(r\). In the coordinate order
\((z,c,e,u,q)\), its six operational phase values are
\begin{align*}
s_0&=(0,0,2,1,1),&s_1&=(1,0,2,1,1),&s_2&=(1,1,1,0,0),\\
s_3&=(1,1,2,1,1),&s_4&=(0,1,2,1,1),&s_5&=(0,0,1,0,0).
\end{align*}
The moves \(0\to1\) and \(3\to4\) are environmental changes.
Moves \(1\to2\) and \(4\to5\) are internally paid route revisions:
each spends one work unit, consumes one active reviser, and temporarily
disables one repairable maintenance component. Moves \(2\to3\) and
\(5\to0\) each accept a fuel packet of four work-equivalent units,
restore one unit each of work, reviser, and maintenance, and export one
unit as waste. The route-dependent fuel-and-repair channel is enabled
by the surviving \(A_s\) catalyst and only under the newly matching
physical route, so revision changes the
available transduction channels. The full ledger
\eqref{eq:countable-example-ledger} remains invariant across this
mature cycle: revision exports the three depleted work equivalents and
fuel repair stores three while exporting one. In the on-board work
balance, each mature packet contributes three accepted work-equivalent
units \(G\): one enters the reserve, two pay for component restoration, and the
fourth packet unit is exported immediately before internal acceptance.
A separate harvester remains active
through the temporary repair state. The reserve stays positive and the same material lineage continues. The cycle returns to the same
operational state while its additive fuel and waste counters increase.

On every bounded time interval the initial inventory plus the Poisson immigration count bounds all free and bound precursor counts. Stopping at each finite inventory bound gives a process with bounded rates. Letting the bound increase proves nonexplosion. On \(C\), \(V(i,n)=n+1\) has drift
\((\mathcal QV)(i,n)=a-bn\), which satisfies
\eqref{eq:countable-drift} outside a finite set. The invariant law is
the product of the uniform law on six phases and a Poisson law with mean \(a/b\) for the precursor count. Indeed the common phase rate preserves uniform mass, and the Poisson probabilities satisfy \(a p_n=b(n+1)p_{n+1}\) for the independent count process. The two processes together communicate throughout \(C\). Thus the paid two-revision,
two-restoration cycle recurs infinitely often after formation. If the
phase-transition rate is \(r\), its stationary revision and reviser
regeneration event rates both equal \(r/3\). From the completely
inactive \(P_0\), the generator closure discovers a finite sequence:
one immigration, one basal activation, \(m-1\) out-tree activations,
one route installation, and two charges. Its length is \(m+4\).
Along this selected sequence \(n\le1\). With
\(\Lambda=a+b+\kappa+m(m-1)\lambda+m\delta+\sigma+\chi+\omega\),
the total exit rate is at most \(\Lambda\). Therefore
\begin{equation}
 \Pr_{P_0}(\tau_C\le T,\tau_C<\tau_D)
 \ge e^{-\Lambda T}
 \frac{T^{m+4}}{(m+4)!}
 a\kappa\lambda^{m-1}\sigma\chi^2>0,
 \qquad
 \Pr_{P_0}(\tau_C<\tau_D)\le\frac{a}{a+\omega}.
 \label{eq:countable-example-birth}
\end{equation}
Because the dispersal clock runs at rate \(\omega\) throughout the
precursor stage, \(\E_{P_0}\tau_{C\cup D}\le1/\omega\), and division
by any positive finite-time lower bound in
\eqref{eq:countable-example-birth}
gives the explicit conditional formation-time bound
\begin{equation}
 \E_{P_0}[\tau_C\mid\tau_C<\tau_D]
 \le \frac{1}{\omega\,\beta(T)},\qquad
 \beta(T)=e^{-\Lambda T}\frac{T^{m+4}}{(m+4)!}
 a\kappa\lambda^{m-1}\sigma\chi^2.
 \label{eq:countable-example-time}
\end{equation}
The positive bound \(\beta(T)\) can be optimised in \(T\), for example
at \(T=(m+4)/\Lambda\). If each ordered catalytic edge is instead
present independently with probability \(p\ge4\log m/m\) and \(m\ge9\),
the strong-connectivity bound of Corollary~\ref{cor:random-assembly}
multiplies \(\beta(T)\) by at least \(1-2/(m-1)\) for the unconditional
probability over reaction graphs and reaction trajectories. The same
local assembly and renewal argument then applies on every connected
graph in that event.
This example has unbounded chemical counts and repeated environmental
changes, with no active model at target entry. This construction demonstrates possibility under the specified assembly rules. Other chemistries need not admit these channels.

\section{Target formation and renewed continuity in continuous-state reaction systems}\label{ext:10498}
\label{sec:continuous-life}

The countable reaction-network theorem does not cover continuously varying
fuel concentration, temperature, mechanical strain, membrane potential, or
spatial transport. The following class retains the same physically calibrated
work transactions, material-constraint interventions, revision-component
inventory, and ancestry-based lineage criterion, while allowing those
continuous variables. It also makes precise which conclusions hold without
choosing a particular activation chemistry.

Let \(\mathsf X\) be a Polish space whose coordinates include discrete
reaction counts and site states, continuous environmental and material
coordinates, the on-board work store, active repair and reviser capacities,
the installed material constraint, and the organisational ancestry marks.
Let \(X_t\) be a conservative, nonexplosive, c\`adl\`ag strong Markov process
up to an absorbing Borel dispersal set \(D\). A useful subclass has the
extended generator
\begin{equation}
 \mathcal L f(x)=b(x)\!\cdot\!\nabla f(x)
 +\frac12\operatorname{tr}\!\left(a(x)\nabla^2f(x)\right)
 +\sum_j\alpha_j(x)\left[f(J_jx)-f(x)\right],
 \label{eq:continuous-generator}
\end{equation}
with any declared reflecting boundaries. Here \(J_j\) is the material
update of an actual reaction channel, and its work and material transaction
is entered in the same pathwise ledger as every flow and diffusion-mediated
transfer. The class includes piecewise deterministic reaction systems
(\(a=0\)), jump diffusions, and the previous countable networks when the
continuous coordinates are absent. The process generator contains no
variable named life, model, or experience. Let \(B\subset\mathsf X\setminus D\)
be a closed target organisation defined by the independent physical
predicates: a same-lineage, work-funded repair and constraint-revision loop
with an internally available route to regenerate the paid capacity to revise.
The initial state \(x_0\notin B\cup D\) has no active maintenance, reviser,
route, or model. Put \(\tau_A=\inf\{t\ge0:X_t\in A\}\). The theorem below
does not assume that target entry occurs. Use the usual completed right-continuous filtration, the strong Markov path identity at the stopping times in use, and absorbing continuation after killing. A finite debut of a closed set is attained by right continuity. For general Borel intermediate sets the proof below works with actual compact visits.

\begin{thm}[Continuous-state target-entry law and timescale]\label{loc:core-physical-8810}
\label{thm:continuous-birth}
For every \(\lambda>0\), set
\begin{equation}
 h_\lambda(x)=\mathbb E_x\!\left[e^{-\lambda\tau_B}
              \mathbf1_{\{\tau_B<\tau_D\}}\right].
 \label{eq:continuous-committor}
\end{equation}
This function determines both the formation probability and its
conditional timescale:
\begin{align}
 h_0(x)&:=\lim_{\lambda\downarrow0}h_\lambda(x)
       =\mathbb P_x(\tau_B<\tau_D),\label{eq:continuous-birth-probability}\\
 \mathbb E_x[\tau_B\mid\tau_B<\tau_D]
 &=\lim_{\lambda\downarrow0}
     \frac{h_0(x)-h_\lambda(x)}{\lambda h_0(x)}
       \quad(h_0(x)>0),\label{eq:continuous-birth-mean}
\end{align}
where the second limit may be infinite. More precisely, \(h_\lambda(x)\) is
the Laplace--Stieltjes transform of
\(H_x(t)=\mathbb P_x(\tau_B\le t,\tau_B<\tau_D)\), so all its values
\(\lambda>0\) uniquely determine the formation-time distribution.
If a bounded function \(f_\lambda\) lies in the stopped extended-generator
domain, equals one on \(B\) and zero on \(D\), has value zero at \(X_{\tau_D}\) almost surely on \(\{\tau_D<\infty,\ \tau_D\le\tau_B\}\) for each start, and satisfies
\begin{equation}
 (\mathcal L-\lambda)f_\lambda=0
 \quad\text{on }\mathsf X\setminus(B\cup D),
 \label{eq:continuous-dirichlet}
\end{equation}
then \(f_\lambda=h_\lambda\). Thus a well-posed physical generator and
Dirichlet problem give an exact, calculable law of target entry for diffusive,
deterministic-flow, and jump reaction systems alike. For \(\lambda>0\),
such a bounded solution is unique in the stated generator domain. The extra failure condition is automatic for closed \(D\). For nonclosed \(D\), the process at a finite first-entry infimum can still lie outside \(D\).
\end{thm}
\begin{proof}\label{loc:core-physical-8844}
The first equality is monotone convergence of
\(e^{-\lambda\tau_B}\mathbf1_{\{\tau_B<\tau_D\}}\) as \(\lambda\downarrow0\).
For the second, on successful trajectories
\((1-e^{-\lambda\tau_B})/\lambda\uparrow\tau_B\). Monotone convergence
gives the possibly infinite limit. The transform identity follows by
integrating against the subprobability distribution of successful hitting
times. Uniqueness of Laplace transforms gives the full distribution.
For the generator statement, the stopped process
\(e^{-\lambda(t\wedge\tau)}f_\lambda(X_{t\wedge\tau})\),
\(\tau=\tau_B\wedge\tau_D\), is a bounded martingale by the extended
Dynkin formula. Its expectation is \(f_\lambda(x)\). As \(t\to\infty\),
the residual on \(\{\tau>t\}\) is bounded by
\(e^{-\lambda t}\|f_\lambda\|_\infty\) and vanishes. On finite exits,
the boundary values give exactly \eqref{eq:continuous-committor}.
The same argument applied to the difference of two bounded solutions
proves uniqueness. No assumption that the first hit occurs almost surely
is needed because \(\lambda>0\).
\end{proof}

The Dirichlet equation gives an exact characterisation under the stated domain and boundary regularity. When a classical solution is unavailable or hard to compute, the following finite test can still establish a positive probability of formation.

\begin{prop}[A reaction-and-transport corridor]\label{loc:core-physical-8870}
\label{prop:continuous-corridor}
Let \(k\ge1\) and let \(U_0,\ldots,U_{k-1}\) be Borel sets disjoint from \(B\cup D\),
with \(x_0\in U_0\). For each
\(i<k-1\), suppose every \(x\in U_i\) has probability at least
\(p_i>0\) of entering \(U_{i+1}\) within \(\delta_i>0\) before
either \(B\) or \(D\). For \(i=k-1\), suppose every \(x\in U_{k-1}\)
has probability at least \(p_{k-1}>0\) of hitting \(B\) within
\(\delta_{k-1}\) before \(D\). Then
\begin{equation}
 H_{x_0}\!\left(\sum_{i=0}^{k-1}\delta_i\right)
 \ge\prod_{i=0}^{k-1}p_i>0.
 \label{eq:continuous-corridor}
\end{equation}
If an independent dispersal clock of rate \(\omega>0\) operates throughout
the precompletion interval, then
\begin{equation}
 \mathbb E_{x_0}[\tau_B\mid\tau_B<\tau_D]
 \le\frac{1}{\omega\prod_i p_i}.
 \label{eq:continuous-corridor-time}
\end{equation}
\end{prop}
\begin{proof}\label{loc:core-physical-8892}
A first visit time defined as an infimum need not itself be a visit. For example, $X_t=t$ enters $(0,1)$ at arbitrarily small positive times but starts at zero. We therefore approximate visits to a Borel set by visits to compact subsets.

For a fixed starting law, encode the history through a finite horizon by the countably many positions at rational grid times capped at that horizon. Right continuity recovers the position at time $t$ as the limit of the positions at grid points rounding $t$ up. Extending by a constant when the limit fails gives a Borel map on codes and times, since convergence in a complete metric is Borel. Include the terminal time as an extra coordinate of this code, censored at a value strictly beyond the horizon if it exceeds the horizon. The constraint on visiting a Borel region before that time is thus a projection of a Borel graph in the product of code, time and state. The same description at a fixed horizon for visits strictly before a time makes the debut a stopping time by right continuity of the completed filtration.

A nonempty Borel graph in a Polish product is the continuous image of Baire space $\mathbb N^{\mathbb N}$. Compose this parametrisation with the code projection to obtain $g$. For $b$ below the projected outer probability, bound the coordinates of the parameter successively by finite integers, retaining projected outer probability greater than $b$ at every finite stage. This is possible by continuity from below of the outer probability induced by the measure, obtained by taking measurable hulls of the increasing sets and intersecting each hull with all subsequent hulls. The closures of the images of the successive restrictions decrease to a set of mass at least $b$. Each point in this intersection is the limit of images from successive stages. Truncate each parameter to all the chosen coordinate bounds. These truncated sequences lie in a compact product and have a converging subsequence. In each fixed coordinate the original and truncated sequences eventually agree. Continuity of $g$ gives the desired image at the limiting parameter. The image of the compact product in the graph is therefore a compact witness of mass at least $b$. Taking $b$ up to the outer probability also proves measurability in the completion by a countable union of compact witnesses inside a measurable hull.

We proceed by backward induction from the assumed bound at the last stage. From any $x\in U_i$ choose $b<p_i$ and $\eta>0$. By the definition of the infimum, there is an actual visit by $\delta_i+\eta$ strictly before termination on the prescribed event. Project the compact graph witness onto the state coordinate. The resulting compact subset of $U_{i+1}$ is reached within the enlarged allowance before termination with probability at least $b$. Its first hit is attained. Apply the strong Markov property there and the induction bound for every starting point in $U_{i+1}$. This gives at least $b\prod_{j>i}p_j$ by $\sum_{j\ge i}\delta_j+\eta$. Let $b$ increase to $p_i$ and $\eta$ decrease to zero, using continuity from above of the terminal probability. This proves \eqref{eq:continuous-corridor} without a loss at any intermediate deadline. The compact subset is chosen for a fixed start only to prove a pointwise inequality. At random restarts we apply that inequality for all states, so no measurable choice of compact subsets is needed.

The independent dispersal time \(E_\omega\) bounds
\(\tau_{B\cup D}\) from above, so
\(\mathbb E\tau_{B\cup D}\le1/\omega\). On successful trajectories
\(\tau_B=\tau_{B\cup D}\). Dividing
\(\mathbb E[\tau_B\mathbf1_{\{\tau_B<\tau_D\}}]\le1/\omega\)
by \(h_0(x_0)\ge\prod_i p_i\) proves the stated conditional mean bound.
\end{proof}

\begin{prop}[An invariant face that excludes formation]\label{loc:core-physical-8908}
\label{prop:continuous-no-birth}
If a measurable set \(S\subseteq\mathsf X\setminus B\) contains \(x_0\)
and is pathwise invariant under the actual transport and reaction dynamics
until dispersal, then \(h_0(x_0)=0\). In particular, if every reaction
creating an indispensable endogenous component needs that component
already present, and the continuous transport cannot create it, the
all-zero component face is invariant. External work flux cannot alter this conclusion unless it enables a face-leaving physical channel.
\end{prop}
\begin{proof}\label{loc:core-physical-8918}
Before dispersal the trajectory remains in \(S\) almost surely and
therefore cannot enter the disjoint set \(B\). For the component test the jumps preserve the face, and the continuous evolution preserves it by the transport hypothesis. One needs this invariance for the actual solution. Vanishing coefficients on the face by themselves do not establish it without suitable uniqueness. For instance $\dot x=2\sqrt{x}$ admits both $0$ and $t^2$ from zero for $t\ge0$.

\end{proof}

To establish persistence after formation, we need more than a positive mean resource balance. The following theorem extends renewable continuity beyond finite or countable chains.

\begin{thm}[Renewable organisation in a Harris class]\label{loc:core-physical-8928}
\label{thm:continuous-renewal}
Let \(C\subseteq\mathsf X\setminus D\) be a physically viable,
Borel set that the process almost surely never leaves from any starting point in it, and whose trajectories retain a nonempty
organisational descendant of the same assembled lineage. Suppose the
restriction of \(X_t\) to \(C\) is positive Harris recurrent with invariant
probability \(\pi\). Let \(K\subseteq C\) be measurable with
\(\pi(K)>0\). Suppose there are \(\Delta>0\) and \(p>0\) such that, from
every \(x\in K\), the marked reaction path during \([0,\Delta]\)
contains, with probability at least \(p\), a finite reaction record
including a fuel-paid repair, an internally work-paid change of a
material constraint followed by regeneration of the revision capacity
it consumed, and an environmental change, all without losing the
descendant lineage. Use the marked strong Markov process, with each complete record measurable by the end of its window.
Then, from every state of \(C\), that complete paid sequence occurs
infinitely often almost surely while the same lineage remains viable.
If the work, maintenance, and reviser coordinates are in the stationary
extended-generator domain with integrable Dynkin identities and their transfer rates are integrable, their
expected stationary net drifts are zero. With the gross-input and cap-spill
conventions of the physical ledgers, these give exactly the corresponding balances between acquisition and expenditure for work, maintenance and reviser stocks.
The probability of entering this renewable class from the inactive
precursor is \(h_0(x_0)\) from Theorem~\ref{thm:continuous-birth} with
\(B=C\), provided \(C\) is a closed target. Under that condition,
\(h_0(x_0)\) is also exactly the probability of reaching \(C\) before
dispersal and then completing infinitely many witness cycles there.
Additional renewable classes outside \(C\) may give other paths to renewable revision.
\end{thm}
\begin{proof}\label{loc:core-physical-8956}
Choose a compact $K_0\subseteq K$ of positive measure by inner regularity. Harris recurrence gives visits from every state of $C$. Define $\sigma_0=\tau_{K_0}$ and $\sigma_{n+1}=\inf\{t\ge\sigma_n+2\Delta:X_t\in K_0\}$. By invariance, the strong Markov property and recurrence, all these stopping times are finite almost surely. Right continuity and compactness ensure actual membership at each visit. The intervals \([\sigma_n,\sigma_n+\Delta]\) are disjoint. At each \(\sigma_n\),
the conditional chance of the complete witness sequence is at least
\(p\). Strong Markov conditioning bounds the probability that none of
the next \(N\) attempts succeeds by \((1-p)^N\). Let \(N\to\infty\)
and take the countable union over all possible starting attempts.
Thus the probability of completing only finitely many successful cycles
is zero. The lineage condition on \(C\) keeps those cycles
ancestrally connected. For the balances, stationarity gives
\(\int_C\mathcal L r\,d\pi=0\) for each stipulated integrable resource
coordinate \(r\). Expanding its physical transaction decomposition gives
the asserted equalities. A reflecting transfer with no instantaneous rate is accounted for by its total over the observation interval in the corresponding balance. For closed \(C\), finite entry is attained. By the strong Markov property there, the conditional probability of subsequent repeated witnesses is one, giving the asserted joint entrance probability.
\end{proof}

\paragraph{A chemical example with uncountably many states.}
Take the preceding multistep catalytic precursor and guarded six-phase
repair--revision cycle, but add an environmental fuel-concentration
coordinate \(Y_t\in[\varepsilon,1]\), with \(0<\varepsilon<1\), obeying
reflected Brownian motion of variance rate \(\sigma^2>0\), driven independently of the jump clocks. Multiply each
assembly and mature-cycle reaction rate by its current \(Y_t\), leaving
precursor immigration \(a>0\), washout \(bn\), and precompletion
dispersal \(\omega>0\) unchanged. The generator on smooth test
functions with reflecting (Neumann) boundary conditions is
\begin{align}
 \mathcal L f(i,n,y)={}&\frac{\sigma^2}{2}\partial_{yy}f(i,n,y)
 +a\,[f(i,n+1,y)-f(i,n,y)]\notag\\
 &+bn\,[f(i,n-1,y)-f(i,n,y)]\notag\\
 &+y\sum_j\lambda_j(i,n)[f(i'_j,n'_j,y)-f(i,n,y)]\notag\\
 &+\mathbf1_{\rm pre}(i)\,\omega[f(D)-f(i,n,y)],
 \label{eq:continuous-example-generator}
\end{align}
where \((i'_j,n'_j)=J_j(i,n)\), the washout term is absent at \(n=0\),
\(\mathbf1_{\rm pre}\) identifies the precompletion material modes, and
\(D\) is absorbing. The sum ranges over every enabled marked jump
whose rate is modulated by \(Y\), including internally paid apparatus
reactions and the two externally imposed mature environmental switches.
Their different work-ledger labels remain explicit. At the
fully inactive precursor
state \((P_0,y_0)\), \(y_0\in[\varepsilon,1]\), no maintenance,
reviser, route, or model is active. The continuous coordinate is an
external reservoir condition, not an already assembled organisation.
Consider the sequence from the countable example with one immigration event, one basal activation, \(m-1\) catalytic activations, one route installation and two charges. Along this sequence, \(y\ge\varepsilon\) pathwise. If \(\Lambda\) bounds
the total jump rate on that finite corridor, including the prescribed channel, the ordered-jump
simplex gives, for every \(T>0\),
\begin{equation}
 \mathbb P_{(P_0,y_0)}(\tau_C\le T,\tau_C<\tau_D)
 \ge e^{-\Lambda T}\frac{T^{m+4}}{(m+4)!}
 a\kappa\lambda^{m-1}\sigma_{\rm ins}\chi^2
 \varepsilon^{m+3}>0.
 \label{eq:continuous-example-birth}
\end{equation}
Here \(\sigma_{\rm ins}>0\) is the route-installation rate constant,
distinct from diffusion amplitude \(\sigma\). The independent
precompletion dispersal clock gives the conditional mean bound
\(1/(\omega\beta(T))\), where \(\beta(T)\) is the right side of
\eqref{eq:continuous-example-birth}. For the mature closed class
\(C=\{0,\ldots,5\}\times\mathbb N_0\times[\varepsilon,1]\), let its
six apparatus transitions occur at rate \(rY_t\). Its invariant law is
the product of the uniform law on six phases, a Poisson law of mean \(a/b\) for the precursor count, and the uniform law on
\([\varepsilon,1]\). Indeed, a uniform initial phase remains uniform conditional on the concentration path, and the independent immigration and washout process preserves its Poisson law. Each time-one transition law is equivalent to this product law \(\pi\). Folding the Gaussian transition law at the reflecting endpoints gives a positive symmetric density and preserves the uniform law. Every count is possible, since all initial molecules can wash out while the number of surviving immigrants has a Poisson law with positive mean. Conditional on the concentration path, the phase increment is Poisson modulo six with positive integrated intensity. This gives irreducibility and excludes a periodic partition. For \(\pi(A)>0\), let \(u\) be the probability of never hitting \(A\) at integer times including zero. For the time-one kernel \(P\), we have \(u=0\) on \(A\) and \(u=Pu\) off it. Invariance gives \(\int_A Pu\,d\pi=0\). Equivalence implies \(u=0\) almost everywhere and then \(Pu=0\) everywhere. Applying this result after each integer gives infinitely many visits. Repeating at each fixed offset in \([0,1]\) and applying Tonelli gives infinite occupation almost surely, hence positive Harris recurrence. For a fixed finite \(N\), take
\(K=\{\text{phase }0\}\times\{0,\ldots,N\}\times
[\varepsilon,1]\), which has positive invariant measure. From any
state in \(K\), insist on exactly the six prescribed mature jumps and
no precursor jump during a window \(\Delta\). Since \(Y_t\ge\varepsilon\),
this complete paid repair--revision--environment cycle has probability
at least
\(e^{-(r+a+bN)\Delta}(r\varepsilon)^6\Delta^6/6!>0\).
It therefore recurs infinitely often by Theorem~\ref{thm:continuous-renewal}. Stationary
revision and reviser-restoration rates are both
\(r\mathbb E[Y]/3=r(1+\varepsilon)/6\). The same work ledger and viability criterion for temporary loss of a repairable site apply as in the
countable witness. This example has uncountably many physical states.
Its target-entry probability, timescale bound, and indefinite renewed
continuity are derived from specified jump-diffusion dynamics rather
than from a finite state enumeration.

Energy flux alone cannot guarantee that an assembly reaction will let the system leave a face on which required species are absent. Nor does it guarantee a safe Harris class. The existence of a usable model must be established separately for the assembled process. Attributing experience would further require an independently justified psychophysical bridge.

\section{Assembly and repeated repair in a spatially varying field}
\label{phys:fields}

A field can gate the arrival of an active part without supplying any of the work stored in it. We calculate the probability of finishing a sequence of such installations before dispersal and the rate of subsequent paid changes. In the model with feedback, the installed material alters the field that controls the next reaction. A calculation that treats the measured field as independent of the reaction history would then use the wrong path law.

\subsection{Material transactions and the signal}
\label{phys:transactions}\label{sec:spatial-rd-life}

Let $m\ge3$ inactive sites include a harvester, a reviser and a repairable component. A passive initial state $P_0$ has zero stored work, no route, no active site and no model. Fix an ordered list of $n=m+3$ installations. A basal reaction activates the harvester. The next $m-1$ reactions activate the remaining sites in parent-before-child order along an outward tree from the harvester. Each requires its active parent, which survives the reaction. Once all sites are active, the reviser installs route zero. The harvester then charges a two-unit store in two separate steps. These material guards and the tree are given. No selection by an unassembled controller is required. Write $P_i$ for the state after $i<n$ installations. The last charge enters $M_0$. An independent exponential clock of rate $\omega>0$ disperses unfinished material to $D$. There are no other precursor reactions.

In mature phase $M_\ell$ the only material transition goes to $M_{\ell+1\bmod6}$. The entries below give the environment, installed route, stored work and active indicators of the reviser and repairable component.
\[
 \begin{array}{c|ccccc|l}
 \ell& z&c&e&u&q&\text{next transition}\\\hline
 0&0&0&2&1&1&\text{environmental change}\\
 1&1&0&2&1&1&\text{route revision}\\
 2&1&1&1&0&0&\text{restoration}\\
 3&1&1&2&1&1&\text{environmental change}\\
 4&0&1&2&1&1&\text{route revision}\\
 5&0&0&1&0&0&\text{restoration}
 \end{array}
\]
Revision spends one unit, consumes the active reviser and temporarily disables the repairable component. The matching route enables the surviving harvester to restore both components and the store. A protected scaffold survives all six transitions. Dispersal, leakage of reserve and other damage are excluded after assembly. The basal external supply covers idle costs during arbitrarily long waiting periods.

Each installation accepts a separate two-unit fuel packet, retains one unit and exports one. Each restoration accepts a four-unit packet, stores three units and exports one. The loss of two components and the reduction in the reserve during revision together export three units. Consequently, with $f_a,f_m$ the installation and restoration packet counts and $w$ the exported work equivalents, every displayed machine transaction preserves
\begin{equation}\label{phys:fieldbalance}
 e+\#\{\text{active sites}\}+\one_{\{\text{route installed}\}}+w-2f_a-4f_m .
\end{equation}
The constant is zero at the specified start. Dispersal exports the remaining material and its stored work. Any ancillary supply or waste has its own entry. In particular, a field reservoir supplies no on-board work credit. The table specifies the physical lineage and records which transitions are funded. A timing calculation by itself cannot establish these inputs.

Each progression from a precursor state has rate $k_iG_t$ at $P_i$, $k_i>0$, and each mature transition has rate $rG_t$, $r>0$. We now specify the local signal $G_t$.

\paragraph{Diffusion with a continuous source.}
Take a bounded connected $C^2$ region $\Omega\subset\R^d$ and measurable $A\Subset\Omega$ of positive volume. Write $T(t)$ for the Neumann heat semigroup of diffusivity $\mathsf D>0$ on $C(\overline\Omega)$ with the uniform norm. For $d\ge2$ we use the positive, strongly continuous semigroup studied by \citet{physNittka}. The boundary is Lipschitz by the local $C^2$ graphs and compactness. Take the principal matrix $\mathsf D I$, zero lower-order coefficients and a zero Robin coefficient. The ellipticity constant is $\mathsf D$. The form $\mathsf D\int_\Omega\nabla f\cdot\nabla h$ annihilates the constant one, so the generator sends it to zero and $T(t)1=1$. The same eigenvector argument gives $T(t)\varphi=e^{-\mathsf D\lambda t}\varphi$ for $-\Delta_N\varphi=\lambda\varphi$. Indeed, the semigroup law gives the orbit derivative by applying the semigroup to the generator value. Apply the eigenvector argument first in $L^2(\Omega)$. Positive-time smoothing then gives continuous representatives of the bounded eigenfunctions. These representatives are unique since every relative neighbourhood of a closure point contains an interior ball.

In one dimension, translate the interval to $(0,L)$, extend the datum evenly and $2L$-periodically and average translations by a centred Gaussian of variance $2\mathsf D t$. Symmetry and periodicity persist, so convolution of Gaussian laws gives the semigroup identity upon restriction. Uniform continuity and the second moment bound on large shifts give uniform convergence to the datum at zero. Differentiating the Gaussian for $t>0$ gives the heat equation and symmetry gives zero endpoint derivatives. On compact positive time intervals the differentiated kernels have integrable Gaussian bounds times polynomials. The smooth Neumann eigenfunctions extend evenly with continuous second derivatives and give the same eigenvector identity.

In either case, positivity and preservation of constants give $\|T(t)\|\le1$. For continuous initial datum $f$, source $\alpha\in C(\overline\Omega)$ and $\beta>0$ put
\begin{equation}\label{eq:spatial-ligand}
 U_t f=e^{-\beta t}T(t)f+\int_0^t e^{-\beta s}T(s)\alpha\,\dd s,
 \qquad w_\infty=\int_0^\infty e^{-\beta s}T(s)\alpha\,\dd s .
\end{equation}
This is the mild solution of $\partial_t w=\mathsf D\Delta_Nw+\alpha-\beta w$. Splitting the integral gives $U_t U_s=U_{t+s}$ and
$\|U_t f-w_\infty\|_\infty\le e^{-\beta t}\|f-w_\infty\|_\infty$.
Thus $w_\infty$ is the unique fixed point. Taking the difference quotient of its fixed-point identity at zero gives $\mathsf D\Delta_N w_\infty=\beta w_\infty-\alpha$ in the generator domain. Conversely, an element satisfying this equation has constant mild orbit by differentiation. Continuous data require no classical compatibility at time zero.

For a deterministic ligand that is not consumed, take $f\ge0$, $\alpha\ge\alpha_0>0$, $u_t=U_t f$ and $G_t=\ell(u_t)$, where $\ell$ is the average over $A$. Applying the order bounds to both terms of \eqref{eq:spatial-ligand} gives
\begin{equation}\label{phys:detguard}
 \frac{\alpha_0(1-e^{-\beta t})}{\beta}\le u_t(\xi)\le
 \overline u=\max\{\|f\|_\infty,\|\alpha\|_\infty/\beta\}.
\end{equation}
The mature target $C$ is the product of the six phases and $0\le u\le\overline u$. This closed order interval is invariant from the given start.

\subsection{Fluctuations and feedback}\label{sec:stochastic-spatial-life}\label{sec:coupled-spatial-life}
\label{phys:forcing}
Allow signed data and take $J\ge1$ independent standard Brownian motions $B^j$, independent also of the primitive reaction clocks. For bounded Neumann eigenfunctions $\varphi_j$ with $\lambda_j\ge0$, set $a_j=\beta+\mathsf D\lambda_j$ and take $\sigma_j>0$. At least one forced mode is nonconstant and of fixed nonzero sign on $A$. Write $X_t$ for the material phase. Use the log activity $v_t$ and occupancy
\begin{align}
 v_t&=w_t+\sum_jY_j(t)\varphi_j,\qquad
 dY_j=(-a_jY_j-c_{X_t,j})\,dt+\sigma_j\,dB_t^j,\quad Y(0)=0,\label{phys:fieldSDE}\\
 G_t&=g_t(Y(t)),\qquad
 g_t(y)=\ell\left(\phi\left(w_t+\sum_j y_j\varphi_j\right)\right),
 \qquad \phi(s)=(1+K e^{-s})^{-1},\quad K>0.\label{phys:occup}
\end{align}
For external noise, take $w_t=U_t f$ and $c_{x,j}=0$. The target comprises all continuous profiles in the six mature phases. For feedback, use $w_t=w_\infty$ and write $g$ for $g_t$. Include a constant mode and a spatially nonconstant mode. Take bounded nonnegative profiles $C_x=\sum_j c_{x,j}\varphi_j$ with $C_{P_0}=0$. Require at least two distinct profiles, at least one of which is nonconstant. The target now includes every $y\in\R^J$ in the six phases. Keep these coordinates in the physical state. The mild spatial law in both cases is
\begin{equation}\label{eq:stoch-spatial-field}
 dv_t=(\mathsf D\Delta_N v_t+\alpha-\beta v_t-C_{X_t})\,dt
                 +\sum_j\sigma_j\varphi_j\,dB_t^j .
\end{equation}
This follows from the eigenvector identity and variation of constants. Phase-dependent inhibition of log activity requires independent calibration of material exchange and dissipation. It cannot replace any packet in \eqref{phys:fieldbalance}.

Here $0<g_t<1$, and $\phi'=\phi(1-\phi)\le1/4$ makes the average $1/4$-Lipschitz in the profile. It is strictly monotone in the coefficient of the selected sign-definite mode since the integrand changes strictly on a set of positive volume. Each successive derivative of $\phi$ is a polynomial in $\phi$. Bounded eigenfunctions therefore allow differentiation in $y$ under the average to every order, with bounded derivatives jointly continuous in $t,y$.

\subsection{The joint law and restart at a successful installation}
\label{phys:fieldpaths}
\begin{lem}\label{loc:physics-historical-75}
In all three models the phase and its field state form a nonexplosive strong Markov process. In the externally driven fluctuating model the pair $(X_t,v_t)$ itself suffices. Conditional on successful entry at $\tau_C$, the future has the law of the process restarted at the actual entry state.
\end{lem}
\begin{proof}\label{loc:physics-historical-78}
For later use, put
\[
 V_j(t)=\frac{\sigma_j^2(1-e^{-2a_jt})}{2a_j},\qquad
 Z_j(t)=\sigma_j\left(B^j_t-a_j\int_0^t e^{-a_j(t-s)} B^j_s\,\dd s\right).
\]
The second expression gives the continuous convolution, starting at zero, of $B^j$ with $\sigma_j e^{-a_j(t-s)}$. Telescoping the left-endpoint sums against the increments of $B^j$ gives the displayed formula by ordinary integration of the deterministic factor. Independent increments make the sums jointly centred Gaussian with covariance given by the Riemann sums of the product of the kernels over the common time interval. Thus for $s\le t$ the covariance is $e^{-a_j(t-s)}V_j(s)$. The increment $Z_j(s+h)-e^{-a_jh}Z_j(s)$ is independent of the past through $s$ and has a centred Gaussian distribution of variance $V_j(h)$. Equivalently $Z_j$ has the path law of $e^{-a_jt}\widetilde B^j_{\sigma_j^2(e^{2a_jt}-1)/(2a_j)}$ by covariance and continuity.

With phase schedule $x$ and starting vector $y^0$, variation of constants gives
\begin{equation}\label{phys:schedule}
 Y_j^x(s)=b_j^x(s)+Z_j(s),\qquad
 b_j^x(s)=e^{-a_js}y_j^0-\int_0^s e^{-a_j(s-u)} c_{x(u),j}\,\dd u.
\end{equation}
This holds segment by segment even when the switches depend on the field. Extend the current hold until another jump occurs. The marks leave the field continuous. The sum of the progression and dispersal intensities $h,d$ has a common upper bound $L$ by \eqref{phys:detguard} or $g_t<1$. Set both to zero at $D$ and continue the background there, or collapse that fibre. Construct a homogeneous Poisson proposal process of rate $L$ with independent uniform marks. At each proposal, assign intervals of lengths $h/L,d/L$ to progression and loss and leave the rest unchanged. There are finitely many proposals in bounded time. This gives right-continuous paths by a measurable recursion using only current and past noises. The continuous-profile space is Polish since $\overline\Omega$ is compact metric.

For an alternative representation, fix the primitive field noises. On the extension with no further reaction from $s$ through $t$ let
\[
 R(s,t)=\exp\left(-\int_s^t(h+d)(u)\,\dd u\right).
\]
Conditional on the number of proposals, their unordered times are independent and uniform. Summing the probabilities of no accepted mark over the proposal count gives this exponential. The next progression and loss densities are $R(s,t)h(t)$ and $R(s,t)d(t)$. These densities integrated through $T$, plus $R(s,T)$, have total one by differentiation. Multiplying at successive jumps gives the density of a prescribed marked schedule $x$ with $l$ jumps at $0<s_1<\cdots<s_l<T$,
\begin{equation}\label{phys:sector}
 W_x=\exp\left[-\int_0^T(h+d)_x(u)\,\dd u\right]
                      \prod_{a=1}^l h_x^{(a)}(s_a).
\end{equation}
Here $h_x^{(a)}$ is the intensity of the indicated event just before $s_a$, evaluated along \eqref{phys:schedule}. The exponential includes survival after the last jump up to $T$. Conditional on the fixed driver, the probability of another event by $T$ at any current time is at most $1-e^{-LT}<1$. Iteration shows that the expansion by exact counts sums to one. In particular, switching requires the weights in \eqref{phys:sector} even when the integration variables $s_a$ are fixed.

At any deterministic cut, split each convolution and use the fresh increments and marked proposals after the cut. For the external model,
\[
 U_h\left(w+\sum_j y_j\varphi_j\right)
     =U_h w+\sum_j e^{-a_j h}y_j\varphi_j .
\]
Thus any two decompositions of the current profile give identical future profiles and mark choices with common drivers, also for redundant modes. In the feedback model retain the whole vector. For calculations involving the vector after dispersal, continue the field at \(D\) with a fixed offset, for example zero. These identities prove the Markov property for the indicated states. Use the filtration generated by the past, with null sets completed. The transition $P_h$ preserves bounded continuous tests. Indeed, with common drivers, continuity of the flows gives convergence up to the first proposal as the initial states converge. The threshold mark has zero probability of a tie conditional on the previous data and proposal time. Induct over the finitely many proposals, then use bounded convergence. One may clip $\ell$ to $[0,\overline u]$ outside the deterministic invariant interval. The same deterministic-time conditional identities hold for the right-continuous filtration by taking decreasing cut times, right continuity of the paths and continuity of $P_h$.

For a measurable time $\tau$ that is finite on $E$, with $E\cap\{\tau\le t\}$ known at $t$ for all $t$, round upward on a dyadic grid. Each rounded-value event intersected with $E$ is known at that grid time by differencing adjacent sublevel sets. Sum the Markov identity there and pass down the grids to obtain, writing $\mathcal X$ for the complete state,
\[
 \E[\one_E f(\mathcal X_{\tau+h})]=\E[\one_E P_h f(\mathcal X_\tau)] .
\]
On the complement of $E$, assign $\tau$ any fixed finite nonnegative value. The indicator $\one_E$ makes both expectations independent of this choice. Bounded continuous tests determine the finite Borel measures. Repeated conditioning at the penultimate time extends the conclusion to any finite list of future times. On $E$, earlier observations are measurable at that time. To see this, round each observation time upwards and truncate it at the deterministic cut used in the sublevel test. A monotone class argument gives the law of the whole path on its coordinate sigma-algebra. Counts are measurable there by the limits of counts on refining grids since there are finitely many jumps on each compact interval.

The mature and dispersed phase sets are both open and closed in the discrete coordinate. From the specified deterministic start, the profile constraint is automatic. A hit strictly before $t$ has a rational witness by right continuity, and a separate test at $t$ covers equality. A finite hit infimum is attained by closedness and right continuity. Since $D$ is absorbing, $E=\{\tau_C<\tau_D,\ \tau_C<\infty\}$ intersected with $\{\tau_C\le t\}$ is just successful entry by $t$. This proves the asserted restart, including entry at a random field state.
\end{proof}

\subsection{Exact formation probability and duration}
\label{phys:flux}
Put $H(t)=\Pr(\tau_C\le t,\tau_C<\tau_D)$ and $h_C=H(\infty)$. These are probabilities from $P_0$. Write $\lambda_i(t,y)=k_i g_t(y)$ for the fluctuating models and $\lambda_i(t)=k_i\ell(u_t)$ for the deterministic one. All time-zero laws below have mass one at the first phase and, when present, the zero vector.
\begin{thm}\label{loc:physics-historical-123}\label{phys:formation}\label{thm:spatial-rd-life}\label{thm:stochastic-spatial-life}\label{thm:coupled-spatial-life}
For the deterministic field, let $p_i(t)$ be the live mass in $P_i$. Let $K_0$ be the upper bidiagonal matrix with diagonal $-k_i$ and superdiagonal $k_i$. Then
\begin{equation}\label{phys:fieldode}
 p'=p(G_tK_0-\omega I),\qquad
 p(t)=p(0)e^{-\omega t}\exp\left(K_0\int_0^tG_s\,\dd s\right).
\end{equation}
For either fluctuating model, the joint precursor subprobability laws have densities $q_i(t,y)$ at all $t>0$. They satisfy the weak initial data above and the following classical equations at positive times,
\begin{align}
 \partial_t q_i
 &=\sum_j\left[\partial_{y_j}\big((a_j y_j+c_{P_i,j})q_i\big)
                 +\tfrac12\sigma_j^2\partial_{y_jy_j}q_i\right]\notag\\
 &\quad-(\lambda_i+\omega)q_i+\one_{\{i>0\}}\lambda_{i-1}q_{i-1}.
 \label{eq:coupled-spatial-forward}
\end{align}
Omit the incoming term at $i=0$. In the external case the spatial operator on the right reduces to
\begin{equation}\label{eq:stoch-spatial-forward}
 \mathcal L^* q_i=\sum_j[a_j\partial_{y_j}(y_jq_i)+\tfrac12\sigma_j^2\partial_{y_jy_j}q_i].
\end{equation}
Define the flux
\begin{align}
 F(t)&=\lambda_{n-1}(t)p_{n-1}(t) &&\text{for the deterministic field},\label{eq:spatial-birth-law}\\
 F(t)&=\int_{\R^J}\lambda_{n-1}(t,y)q_{n-1}(t,y)\,\dd y
                                  &&\text{for either fluctuating field}.\label{eq:stoch-spatial-birth-law}
\end{align}
Then $0<h_C<1$ and
\begin{align}
 H(t)&=\int_0^tF(s)\,\dd s,\qquad h_C=\int_0^\infty F(s)\,\dd s,\notag\\
 \E[\tau_C\mid\tau_C<\tau_D]
   &=h_C^{-1}\int_0^\infty s F(s)\,\dd s\le-\frac{\log h_C}{\omega}.\label{eq:spatial-birth-time}
\end{align}
\end{thm}
\begin{proof}\label{loc:physics-historical-154}
The deterministic hold intensities are continuous. Over an interval of length $\delta$ starting at $t$, two or more proposals occur with probability $O(\delta^2)$ and the respective probabilities of a single progression and a single loss are $\delta\lambda_i(t)+o(\delta)$ and $\delta\omega+o(\delta)$. The resulting right derivative gives \eqref{phys:fieldode} since its right side is continuous. Differentiating the exponential verifies the formula and multiplying by its inverse gives uniqueness. This calculation also works conditional on an externally driven field path. With feedback, the measured path is affected by the installed phases, so we use the joint law.

\paragraph{The precursor densities.}
For a fixed schedule through $T>0$, set
\[
 B_j(s,T)=e^{-a_j(T-s)}V_j(s)/V_j(T)\in[0,1],\qquad
 R_j(s)=Z_j(s)-B_j(s,T)Z_j(T),\qquad 0\le s\le T .
\]
The covariance formula gives zero covariance of the vector of all residuals at any finite list of times with $Z(T)$. Its joint Gaussian characteristic function with that endpoint therefore factors. Equality on evaluations at countably many dense times implies independence of the full continuous residual path and endpoint. Write $\varrho_{b,V}$ for the product normal density of means $b_j$ and variances $V_j$. For any nonnegative measurable test of endpoint and path we have, dropping the schedule superscript on $b$,
\begin{align}
 \E\,\Psi(Y^x(T),Y^x)
 &=\int_{\R^J}\varrho_{b(T),V(T)}(y)\,\E\,\Psi(y,\widehat Y^y)\,\dd y,\notag\\
 \widehat Y^y_j(s)&=b_j(s)+R_j(s)+B_j(s,T)(y_j-b_j(T)).
 \label{phys:bridge}
\end{align}
Indeed, substituting the actual endpoint reconstructs the path, and the independent residuals then have their unconditioned law.

At $P_i$ exactly $i$ progressions have occurred. Scale their times to $Tu_1,\ldots,Tu_i$ in the ordered unit simplex $\Delta_i$ and put $u_0=0$, $u_{i+1}=1$. Applying \eqref{phys:bridge} with the endpoint indicator times \eqref{phys:sector} and integrating the times gives
\begin{equation}\label{phys:density}
 q_i(T,y)=T^i\int_{\Delta_i}
    \varrho_{b(T),V(T)}(y)\,\E\,W_x(\widehat Y^y)\,\dd u .
\end{equation}
The zero-switch simplex has mass one. Nonnegativity permits interchanging the integrals. Each time contributes one factor $T$. The progressions use $\lambda_l(Tu_{l+1},\widehat Y^y(Tu_{l+1}))$ for $0\le l<i$ and the exponent integrates $\lambda_l+\omega$ on every holding interval, including the last. The Gaussian factor belongs to a prescribed schedule inside the integral. The conditional field given the observed jumps would itself be reweighted by their likelihood.

To obtain a pointwise equation, we first establish regularity. Fix $0<d_0\le T\le d_1<\infty$ and put $h_l=s\wedge(Tu_l)$. The displacement is
\[
 b_j(s)=e^{-a_js}y_j^0-\sum_{l=0}^i\frac{c_{P_l,j}}{a_j}
             [e^{-a_j(s-h_{l+1})}-e^{-a_j(s-h_l)}].
\]
The brackets are nonnegative and telescope to $1-e^{-a_js}$. Thus $|b_j|\le |y_j^0|+\max_l|c_{P_l,j}|/a_j$, with joint continuity through collapsed intervals. For fixed continuous noise paths the residuals and $B_j$ are continuous at moving times $s\le T$, with denominators bounded below by $V_j(d_0)>0$. The coefficient of $y_j$ in the spatial log activity is $B_j(s,T)\varphi_j$. The bounds $|\phi'|,|\phi''|\le1/4$ give uniform bounds on the first two endpoint derivatives after spatial averaging. For an integrated intensity, change variables on each segment to $s=T(u_l+v(u_{l+1}-u_l))$, $0\le v\le1$. This gives bounded continuous endpoint derivatives through order two for each segment, then for the exponential, the finite product and $T^i W_x$ by the product rule. This calculation does not differentiate with respect to jump times or differentiate any sample path.

The Gaussian factor and its first two derivatives are bounded by $C(1+\|y\|^2)e^{-b_0\|y\|^2}$ for some $C,b_0>0$ uniformly on the window. Indeed, the variances lie in a compact subinterval of $(0,\infty)$ and the means are uniformly bounded. Each differentiation of the density introduces at most one linear factor. A drift adds at most one further degree. Translations by a coordinate increment of absolute value below one retain an integrable bound of this form with a weaker exponent, since $\|y+z\|^2\ge\|y\|^2/2-\|z\|^2$. Thus differentiated integrals in \eqref{phys:density} are justified by dominated convergence. The resulting spatial derivatives are jointly continuous in $T,y$ with integrable Gaussian bounds. For any phase with the vector retained, including mature ones, absolute continuity alone also follows by looking back a time $\delta>0$. The endpoint law of the uninterrupted free evolution assigns zero mass to any Lebesgue-null set, while the probability of a proposal is at most $L\delta$. Now let $\delta\downarrow0$.

\paragraph{The forward equation.}
For a bounded continuous test $f$ of the phase and vector, compare the true transition over time $u$ with motion in the unchanged phase, using the same continuous noises. Conditional on these noises, subtract the terminal value of the test under free motion on each branch with a first event. Their total probability is at most $Lu$. Replacing motion after the first event by uninterrupted motion in its new phase has error at most $2\|f\|_\infty L^2u^2$. Scaling the first event time to $uv$, dividing by $u$ and using continuity between jumps gives the jump contribution
\[
 \mathcal J f=h(f_{\rm next}-f)+d(f_D-f).
\]
The difference quotient for this comparison is bounded by $2L\|f\|_\infty$, so we may integrate over the new noises and the initial state.

Take $f(x,y)=p_x e^{\mathrm i\xi\cdot y}$ with $|p_x|\le1$. During a free hold in $x$ the coordinate means are $e^{-a_j u}(y_j+c_{x,j}/a_j)-c_{x,j}/a_j$ and the innovation variances are $V_j(u)$. Differentiating the Gaussian transform at zero gives
\[
 \mathcal L_x f=f\sum_j[-\mathrm i\xi_j(a_jy_j+c_{x,j})-\sigma_j^2\xi_j^2/2].
\]
For the free difference quotient, $|e^z-1|\le |z|$ when $\Re z\le0$, applied to the increment of the exponent, gives an integrable bound by
$\sum_j(|\xi_j|(a_j|y_j|+|c_{x,j}|)+\sigma_j^2\xi_j^2/2)$.
The first moment is finite at any fixed time by \eqref{phys:schedule}, bounded offsets and Gaussian moments even with random switches. Conditioning at time $t$ now gives the right derivative of the expected test as $\E[(\mathcal L_X+\mathcal J)f]$ there.

Select $p_x=\one_{\{x=P_i\}}$. The jump term has exactly the loss and predecessor terms of \eqref{eq:coupled-spatial-forward}. Integrating by parts in $y$ in the other term gives the transform of its divergence and second derivatives, with the positive sign on $c_{P_i,j}$ inside the divergence. The preceding bounds justify the integrations and give continuity of the transformed right side on each positive time window. Apply the following fact separately to the real and imaginary parts. A continuous real function with continuous right derivative equals its initial value plus the integral of that derivative. Indeed, after subtracting the integral and then $\epsilon t$, the minimum on any closed subinterval must be at its right endpoint by the negative right derivative. Apply this also to the negative difference and let $\epsilon$ decrease to zero.

Write $R_i$ for the right side of \eqref{eq:coupled-spatial-forward}. By integration of the transform identity,
$q_i(t,\cdot)-q_i(s,\cdot)-\int_s^t R_i(u,\cdot)\,\dd u$
has zero Fourier transform for $0<s<t$. Fubini applies by the same envelopes. Uniqueness for finite measures applied to positive and negative parts, followed by continuity and full support of Lebesgue measure, gives zero at every vector. Differentiating the continuous integral gives the asserted time derivative. Right continuity at the initial state gives convergence on bounded continuous tests to the specified initial atom.

\paragraph{Flux and the independent dispersal time.}
Apply the jump calculation to the indicator of the mature phases. The sole entrance is from $P_{n-1}$, with no exit. The expected incoming intensity is continuous in time by path continuity between jumps, absence of fixed-time jumps and bounded convergence. Thus integrating the right derivative gives $H(t)=\int_0^tF(s)\,\dd s$, also directly from \eqref{phys:fieldode} in the deterministic case. Equality of interval masses identifies the distribution of successful formation times. Monotone convergence gives the infinite integral and its first moment.

Suppress dispersal in a potential trajectory. Use independent exponential thresholds $E_i$ of rates $k_i$ on accumulated signal $\int G_s\,\dd s$ for the successive stages, independent of the primitive field noises. At each new stage the next threshold is fresh. On extending that hold its survival probability is $\exp(-k_i\int G_s\,\dd s)$ over the elapsed interval. With the independent dispersal clock this gives exactly the competing densities in \eqref{phys:sector}. The argument holds even though the next signal segment depends on earlier crossings. Write $S=\sum_i E_i$ and let $\tau_*$ be the potential time to reach $S$, with value infinity if necessary. With $U=\overline u$ in the deterministic case and $U=1$ otherwise, $\tau_*\ge S/U$. Writing $Y=e^{-\omega\tau_*}$ with zero at infinity gives
\begin{equation}\label{eq:coupled-spatial-birth-law}
 H(t)=\E[Y\one_{\{\tau_*\le t\}}],\qquad
 h_C=\E Y\le\E e^{-\omega S/U}=\prod_i\frac{k_i U}{k_i U+\omega}
 \le\frac{k_0U}{k_0U+\omega}<1 .
\end{equation}
The product follows by integrating each exponential density. Positivity is proved just below. Regardless of the first moment of $\tau_*$, the successful first moment equals $\E[-Y\log Y]/\omega$ with $0\log0=0$. Concavity gives $\E[-Y\log Y]\le-h_C\log h_C$, proving \eqref{eq:spatial-birth-time}.
\end{proof}

\subsection{Positive lower bounds without conditioning on a switched trajectory}
\label{phys:corridor}

Let $k_{\max}=\max_i k_i$, $\mathcal F(x)=\Pr(S\le x)$. Suppose a primitive-noise event of probability at least $p$ ensures $G_s\ge\gamma>0$ on $[t_0,t_0+T]$ while incomplete, uniformly over all possible precursor schedules. Then
\begin{equation}\label{eq:spatial-birth-bound}
 H(t_0+T)\ \ge\ p e^{-\omega(t_0+T)}\mathcal F(\gamma T)
 \ \ge\ p e^{-\omega(t_0+T)-k_{\max}\gamma T}
              \frac{(\gamma T)^n}{n!}\prod_i k_i .
\end{equation}
Indeed, on the indicated event $S\le\gamma T$ forces completion by the deadline in the absence of dispersal, even if some progress occurred before $t_0$. The thresholds and dispersal time are independent of this noise event. On the simplex of nonnegative waiting times summing to at most $x$ their joint threshold density is at least $e^{-k_{\max}x}\prod_i k_i$. The simplex volume $x^n/n!$ follows by integrating the corresponding $(n-1)$-dimensional volume. This proves \eqref{eq:spatial-birth-bound}. For any such positive lower bound $\mathcal B$ the conditional mean in \eqref{eq:spatial-birth-time} is at most $-\log(\mathcal B)/\omega\le1/(\omega\mathcal B)$.

For the deterministic ligand, take $p=1$, $t_0>0$ and $\gamma=\alpha_0(1-e^{-\beta t_0})/\beta$. In particular
\[
 0< e^{-(k_0\overline u+\omega)t_0-(k_{\max}\overline u+\omega)T}
       \frac{(\gamma T)^n}{n!}\prod_i k_i\ \le\ H(t_0+T)
\]
by dropping the advantage of possible early progress and weakening the bound on the exponent. The lower signal persists thereafter, so $\tau_*\le t_0+S/\gamma$ and $h_C\ge e^{-\omega t_0}\prod_i\frac{k_i\gamma}{k_i\gamma+\omega}$. At constant signal $U=\gamma$ from time zero we can set $t_0=0$ and this agrees with \eqref{eq:coupled-spatial-birth-law}.

For either noisy signal and any $T>0$, set
\begin{align*}
 b_T&=\sqrt{2T\log(8J)},&
 c_j^*&=\max_{i<n}|c_{P_i,j}|,&
 m_T&=\min_{\substack{0\le s\le T\\ \xi\in\overline\Omega}}w_s(\xi),\\
 R_T&=\sum_j\|\varphi_j\|_\infty(\sigma_j b_T+c_j^*/a_j),&
 \gamma_T&=\phi(m_T-R_T).
\end{align*}
Continuity on a compact set ensures that the minimum is attained. We claim the simultaneous event
\begin{equation}\label{phys:fieldmax}
 |Z_j(s)|\le \sigma_j b_T\quad(1\le j\le J,\ 0\le s\le T)
\end{equation}
has probability at least $3/4$. For a single coordinate, omit $j$ and let $\theta=b_T/(\sigma T)$. Then
$D_s=e^{-\sigma^2s\theta^2/2}\cosh(\theta Z(s))$
is a nonnegative supermartingale starting at one. Indeed, the conditional expectation of the hyperbolic cosine at $s+h$ equals $\exp(V(h)\theta^2/2)\cosh(\theta e^{-ah}Z(s))$ by the Gaussian innovation, and $V(h)\le\sigma^2 h$. At a first strict crossing of the absolute bound on a finite dyadic grid, $D_s\ge\frac12 e^{b_T^2/(2T)}$. The stopped expectation is at most one by summing the grid increments multiplied by the indicators of no previous crossing. Refining the grids and using continuity gives a crossing probability at most $2e^{-b_T^2/(2T)}$. Sum over $J$.

By \eqref{phys:schedule} the displacement of coordinate $j$ before assembly is at most $c_j^*/a_j$ in absolute value, uniformly in the schedule. Thus \eqref{phys:fieldmax} gives the required lower bound $\gamma_T$ on occupancy throughout the part of the interval before completion. We obtain
\begin{equation}\label{eq:coupled-spatial-bounds}
 H(T)\ge \tfrac34 e^{-(\omega+k_{\max}\gamma_T)T}
                   \frac{(\gamma_T T)^n}{n!}\prod_i k_i>0 .
\end{equation}
For example, with external noise, put $\gamma'_T=\phi(m_T-2R_T)\le\gamma_T$. The weaker but explicit estimate
\begin{equation}\label{eq:stoch-spatial-bounds}
 H(T)\ge \tfrac12e^{-(\omega+k_{\max})T}
                   \frac{(\gamma'_T T)^n}{n!}\prod_i k_i
\end{equation}
also holds with feedback if only the noise contribution in $R_T$ is doubled. In particular a field with no deterministic lower bound on its infinite path nevertheless permits a quantitative positive formation probability on every fixed positive horizon. If the basal channel is removed, the initial inactive face has no outgoing progression, giving $h_C=0$.

\subsection{Long-run paid changes, including feedback}
\label{phys:rates}
\begin{thm}\label{loc:physics-historical-270}\label{phys:fieldcontinuity}
After formation, the protected apparatus completes infinitely many cycles almost surely. Its revision rate and its reviser-restoration rate both tend to $r\bar g/3>0$, with the following time averages.
\begin{enumerate}
\item For the deterministic ligand, $\bar g=\ell(w_\infty)$.
\item With external fluctuations, writing $\mathcal N(0,v)$ for a centred normal law of variance $v$,
\begin{equation}\label{eq:stoch-spatial-rate}
 \bar g=\int_{\R^J}\ell\left(\phi\left(w_\infty+\sum_jy_j\varphi_j\right)\right)
                   \prod_j\mathcal N(0,\sigma_j^2/(2a_j))(\dd y_j)\in(0,1).
\end{equation}
\item With feedback, the mature phase and mode process has a unique invariant probability $\Pi$, is positive Harris recurrent and ergodic from every finite start, and
\begin{equation}\label{eq:coupled-spatial-rate}
 \bar g=\sum_{\ell=0}^5\int_{\R^J} g(y)\,\Pi(\{M_\ell\},\dd y)
 \ \ge\ \tfrac12\phi(m_\infty-L_\varphi\sqrt{2\mathcal K})>0 ,
\end{equation}
where $m_\infty=\min w_\infty$, $a=\min_j a_j$, $c=\max_\ell\|\mathbf c_{M_\ell}\|_2$,
$\mathcal K=c^2/a^2+\sum_j\sigma_j^2/a$ and $L_\varphi^2=\sum_j\|\varphi_j\|_\infty^2$.
\end{enumerate}
Thus, from the passive initial state, the probability of assembly followed by indefinitely many funded cycles is exactly $h_C$.
\end{thm}

\begin{proof}\label{loc:physics-historical-290}
The deterministic case of the time average follows by exponential convergence in \eqref{eq:spatial-ligand}, with positivity by \eqref{phys:detguard}. We prove the stochastic averages from a drift bound and an explicit common component of the time-one transition. Use the mature feedback process for the joint assertion. For external fluctuations the modes alone are autonomous, and the same argument applies to them with zero offsets and no phase.

\paragraph{Moments before stationarity.}
Write $V(y)=\|y\|_2^2$, $S_0=\sum_j\sigma_j^2$, and $v(t)=\E V(Y(t))$ for any finite start. Over a time interval of length $h$ the endpoint is $X+U$, where $X$ is the free evolution from $Y(t)$ and $U$ is the integrated offset. Independent innovations of variance at most $\sigma_j^2h$ give $\E\|X\|^2\le e^{-2ah}v(t)+hS_0$. The diagonal contraction in the convolution gives $\|U\|\le ch$, also when $U$ depends on those innovations. Applied from time zero, these bounds ensure finite moments at each fixed time. Young's inequality gives
\begin{align*}
 v(t+h)&\le(1+ah)(e^{-2ah}v(t)+h S_0)+(1+1/(ah))c^2h^2\\
 &\le e^{-ah}v(t)+(1-e^{-ah})(1+ah)^2\mathcal K
\end{align*}
using $1+ah\le e^{ah}$ and $ah\le(1-e^{-ah})(1+ah)$. Iterating on $n$ equal intervals of length $T/n$ and then taking $n\to\infty$ yields
\begin{equation}\label{phys:drift}
 P_T V(x)\le e^{-aT}V(x)+(1-e^{-aT})\mathcal K,
\end{equation}
where $V$ ignores the phase. This avoids any assumption of an initial stationary moment.

\paragraph{A common component of the transition.}
Fix $R>2\mathcal K$. From any initial phase with $V\le R$ choose $l\in\{0,\ldots,5\}$ successive jumps ending at $M_0$. In \eqref{phys:sector} prescribe exactly these jumps by time one with jump $i$ in $((i-1)/6,i/6)$. The volume of the set of jump times is $6^{-l}\ge6^{-5}$, including the empty schedule. For each such schedule $|b_j(s)|\le B_j^*=\sqrt R+c/a_j$. The endpoint density in \eqref{phys:bridge} on the cube $[-1,1]^J$ is at least
\[
 D_*=\prod_j\left[(2\pi V_j(1))^{-1/2}
                \exp\left(-\frac{(1+B_j^*)^2}{2V_j(1)}\right)\right]>0 .
\]
Generate the residuals in \eqref{phys:bridge} by an independent free path. On the event \eqref{phys:fieldmax} for that sample with $T=1$, $|R_j(s)|\le2\sigma_j b_1$. Hence for every endpoint in the cube
\[
 |\widehat Y_j^y(s)|\le 2B_j^*+1+2\sigma_j b_1=:L_j,\qquad
 g(\widehat Y^y(s))\ge\eta=\phi\left(m_\infty-\sum_j L_j\|\varphi_j\|_\infty\right)>0 .
\]
The entire likelihood \eqref{phys:sector} is at least $e^{-r}\min(1,r\eta)^5$ there. Thus $P_1(x,\cdot)$ dominates the same measure $\tau$ for all these starts. Take Lebesgue measure on the cube in phase $M_0$ multiplied by
$6^{-5}D_*(3/4)e^{-r}\min(1,r\eta)^5$.
For autonomous modes take simply the common lower Gaussian density on the cube. In either case $\varepsilon=\tau(\text{all})\in(0,1]$.

\paragraph{Existence, uniqueness and occupation.}
Set $q=e^{-a}$, $B=(1-q)\mathcal K$ and $\delta=\varepsilon/(B+1)$. For a measurable test $f$ satisfying
$|f(x)-f(z)|\le W(x)+W(z)$ with $W(x)=b(1+\delta V(x))$, subtract the constant $\inf_z(f(z)+W(z))$. The inequality ensures this infimum is finite and the centred test has modulus at most $W$. Write $s=V(x)+V(z)$. Cancel the common integrals of the centred test when $s\le R$ and bound the two residual measures using \eqref{phys:drift}. This yields
\[
 |P_1f(x)-P_1f(z)|\le
 b\{2(1-\varepsilon\one_{\{s\le R\}})+\delta(qs+2B)\}.
\]
The ratio of the right side to $b(2+\delta s)$ is uniformly below one for $b>0$. At $s\le R$ the numerator after removing $b$ falls short by at least $2(\varepsilon-\delta B)>0$. For $s>R$ the deficit fraction $\delta(1-q)(s-2\mathcal K)/(2+\delta s)$ is increasing from a positive value. Choose a common factor $0<\rho<1$. Starting with $b=1/2$ for $0\le f\le1$ and iterating gives
\[
 |P_n f(x)-P_n f(z)|\le \rho^n [2+\delta(V(x)+V(z))]/2 .
\]
Integrate $z$ against $P_k(x,\dd z)$. The difference of $P_n f(x)$ and $P_{n+k} f(x)$ is bounded uniformly in $k,f$ by $d_n(x)=\rho^n[2+\delta(2V(x)+\mathcal K)]/2$.

Thus these laws converge in total variation. Specifically, their limiting set function is finitely additive and normalised. For any increasing union, approximate the limiting set function uniformly by a probability measure sufficiently far along the sequence and use continuity from below of that measure. This proves countable additivity. Integrating level sets gives convergence for every $0\le f\le1$. The comparison of two initial states makes the limit $\Pi$ independent of $x$. Applying convergence to $P_1f$ gives invariance. Bounded convergence against any invariant probability proves uniqueness without assuming a moment under that probability. Every fractional-time transition commutes with $P_1$, hence preserves $\Pi$ by uniqueness. Testing on $V\wedge n$ and using \eqref{phys:drift} before increasing $n$ gives $\Pi V\le\mathcal K$.

For any fixed measurable $0\le f\le1$ let $F_t=f(\mathcal X_t)-\Pi f$. With $t\ge s$, condition at $s$ and apply the convergence bound to the test after the fractional part of $t-s$. By \eqref{phys:drift}
\[
 |\E_x F_s F_t|\le \E_x d_{\lfloor t-s\rfloor}(\mathcal X_s)
        \le C_x e^{-\alpha(t-s)},\qquad \alpha=-\log\rho>0
\]
for a finite $C_x$. Boundedness permits integration over the time square. The second moment of $T^{-1}\int_0^T F_t\,\dd t$ is at most $2C_x/(\alpha T)$. It is summable along $T=n^2$, so those deviations tend to zero almost surely. Between successive squares, the integral of the uncentred $f$ is monotone and the ratio of times tends to one. The average therefore converges almost surely to $\Pi f$ at all times and from every finite start, for each fixed test. Applying this result to the indicator of any set of positive $\Pi$-mass gives infinite occupation time almost surely. This proves Harris recurrence with a finite invariant probability. For the integer chain the same calculation with geometric sums gives infinite visits. Moreover, for any fixed positive lag and terminal phase, the simplex for the prescribed number of jumps has positive volume, and \eqref{phys:bridge} has positive density and positive weight at every finite endpoint. The complete transition is absolutely continuous by summing the sectors. Equivalence to counting measure times Lebesgue measure excludes a periodic partition.

In the external model the independent Gaussian product in \eqref{eq:stoch-spatial-rate} is invariant by the innovation variance identity
$e^{-2a_jt}\sigma_j^2/(2a_j)+V_j(t)=\sigma_j^2/(2a_j)$.
This identifies the limiting mode law. The difference between the observed occupancy and its fixed-background value is bounded by $e^{-\beta t}\|f-w_\infty\|_\infty/4$ for initial profile $f$. Its integral over all time is finite, proving \eqref{eq:stoch-spatial-rate}. With feedback, a Gaussian marginal of this form need not persist. Since $\Pi V\le\mathcal K$, at least half the mass has $\|Y\|\le\sqrt{2\mathcal K}$. Spatial Cauchy--Schwarz gives $v\ge m_\infty-L_\varphi\sqrt{2\mathcal K}$ throughout that set, proving \eqref{eq:coupled-spatial-rate}. Strictly positive $1-g$ at every finite state gives $\bar g<1$.

\paragraph{From exposure to actual changes.}
Let $N_t$ count the material transitions from a mature start and $A_t=\int_0^t r G_s\,\dd s$. We have shown $A_t/t\to r\bar g$. With feedback, the count conditional on the observed field need not be Poisson. Instead multiply all mature transition intensities by $e^\theta$ for a fixed real $\theta$, leaving the field equations and conditional marks unchanged. For a prescribed schedule and driver, the change in \eqref{phys:sector} is the factor $e^{\theta N_t-(e^\theta-1)A_t}$, including the last survival interval. A zero-intensity transition has zero weight under both laws. The scaled rates are still bounded, so summing the normalised sectors gives
\[
 \E\exp\{\theta N_t-(e^\theta-1)A_t\}=1 .
\]
At integer $n$ multiply by $e^{-n\theta^2}$ for $\theta\ne0$. The expected sum over $n$ is finite, so almost surely, for all sufficiently large integers,
$\theta N_n/n\le(e^\theta-1)A_n/n+\theta^2$.
Intersect these events for $\theta=\pm1/k$, $k\ge1$. The two signs give upper and lower limits, which coincide as $k\to\infty$. Monotonicity then gives $N_t/t\to r\bar g$ for real times.

In the fixed cyclic order, the transition $j$ places after the initial one, $0\le j<6$, occurs $\lfloor(N_t+5-j)/6\rfloor$ times. Each of the two paid pairs differs in count from $N_t/3$ by at most two. In the stationary feedback model the six mean fluxes are also equal since the generator balance of each phase indicator equates incoming and outgoing flux, and their sum is $r\bar g$. The actual label rates are therefore $r\bar g/3$, at least $r\phi(m_\infty-L_\varphi\sqrt{2\mathcal K})/6$ in the feedback case.

After entry, the full transition law on the six phases coincides with the mature law term by term in \eqref{phys:sector}. The same holds for all finite observations by composition. The path result in Section~\ref{phys:fieldpaths} transfers the almost sure count limits from every such start to the random entrance state on success. A finite initial delay has no effect on a time-normalised limit. A positive limiting rate implies infinitely many cycles. The protected transitions in the table and the balance \eqref{phys:fieldbalance} certify payment along those cycles. This proves the joint probability assertion.
\end{proof}

The field need never return to exactly the same profile. The conclusion depends on the specified seed, finite set of modes, basal supply and protected mature transitions. An independent lethal shock of fixed positive rate after entry has survival probability tending to zero. A finite cumulative shock hazard need not have that effect. Neither the signal law nor the paid cycle implies that an arbitrary physical mixture will assemble this apparatus.

\section{Reproductive lineage continuity across alternating transitions}\label{ext:11160}
\label{sec:branching-lineage}

The countable reaction theorem treats an apparatus that repeatedly repairs itself. An organisation can also transmit the machinery for harvesting work and revising constraints to its descendants by paying for reproduction. Definition~\ref{def:physical-lineage} already permits division into descendant
branches, but it distinguishes the persistence of a descendant branch from the lifetime of an individual apparatus. The distinction matters here. The theorem below
concerns a single \emph{genealogical material lineage}. Each individual may
die after copying, while the connected lineage continues.

Let a passive, model-free precursor follow the reaction generator of
Section~\ref{sec:countable-birth}, and let \(b\) be a particular first
assembled state containing an active harvester, a physical constraint
\(c=0\), environmental phase \(z=0\), and internally operated, fuel-powered machinery for repair, copying and constraint revision. Its first-entry law is derived from the precursor
chemistry:
\[
 H_b(t)=\Pr_{x_0}(\tau_b\le t,\tau_b<\tau_D),\qquad
 p_b=\lim_{t\to\infty}H_b(t).
\]
Theorem~\ref{thm:countable-birth} computes this law by exhausting the state space with finite restrictions of the generator. In particular, \(p_b=0\) if the pre-failure reaction closure
does not reach \(b\). The assumptions about reproduction do not provide a mechanism for initial assembly.

After entry into \(b\), let generations have duration \(\Delta>0\), and
let the externally imposed regime protocol alternate
\(0,1,0,1,\ldots\) from that entry time. For a fixed external calendar independent of assembly time, separate the entry law by phase. If entry leaves only a partial first generation, include the residual time in the entry state and use the corresponding first-generation law before applying the full-generation recursion. An
individual with material constraint \(c=z\) in regime \(z\) completes a
Poisson number \(N_z\) of offspring with mean \(\lambda_z\ge0\) during its
generation. An individual with \(c\ne z\) completes none. Each completed
offspring is a material descendant of its parent. It first inherits a
route precursor with \(c=z\) from the parental template. An internally enabled reaction with a positive work cost then changes that material
constraint to \(1-z\). A further fuel-paid internal reaction restores
the active revision component consumed by that change. Completion
also assembles a new harvester and repair machinery. Thus each completed
copy performs a physical revision of the \emph{descendant lineage}'s
work-harvesting constraint before the next environmental change, and
regenerates its capacity for later revision. The parent remains present
until those offspring are assembled.
Completed offspring enter a protected, lineage-bearing ready state and
begin their own copying only at the next generation boundary. Any
protection work is included in their accepted packets.
At that boundary every parent apparatus expires after its completed
offspring are present. No parent carries over to the next cohort.
Thus \(Z_{n+1}\) counts exactly the new descendants activated in the next regime, and the parent--offspring overlap preserves ancestry.
Offspring numbers of different parents and generations are independent
conditional on the fixed regime sequence. One realisation is a Poisson
stream of completed, fuel-paid copy reactions of rate
\(\lambda_z/\Delta\) while the parent is active. A separate accepted fuel
packet and measured passive material feedstock accompany every completion.
The stipulated \(\lambda_z\) measures the mean number of \emph{completed} offspring after
all assembly, route-switch, and reviser-restoration steps, rather than
unpaid initiations.
The parental template or catalyst supplies the organisational ancestry
edge, while the feedstock supplies the added matter. Each packet
contributes an internal work-equivalent amount
\(c_z=a_z+\rho_z+b_z>0\), where \(a_z>0\) pays assembly of the new
harvester, repair path, and initial reviser, \(\rho_z>0\) pays its
internal constraint switch, and \(b_z>0\) pays regeneration of the
reviser consumed in that switch. It is debited to those operations, with a
separately exported waste amount \(w_z>0\). A maintenance packet pays any
parent running cost. These are transactions in
\eqref{eq:physical-work-ledger}, so arbitrarily many offspring require arbitrarily many accepted packets.
These Poisson laws assume no hard upper bound on packets or completed copies within a generation of positive mean. The copying apparatus and its own revision capacity are regenerated in
every completed descendant. There is no model register in these dynamics.

\begin{thm}[Exact alternating-lineage threshold, probability, and time]\label{loc:core-family-77}
\label{thm:branching-lineage}
Assume the fixed assembled state \(b\) is entered before dispersal with
law \(H_b\) above, and the post-entry reproduction law is independent of
the precursor path given \(b\). Let \(Z_n\) be the number of descendants
alive at generation \(n\), starting with \(Z_0=1\) of type \(0\).
Define the two-generation probability generating function
\begin{equation}
 G(s)=\exp\!\left\{\lambda_0
       \left[\exp\{\lambda_1(s-1)\}-1\right]\right\},
 \qquad m=G'(1)=\lambda_0\lambda_1.
 \label{eq:branching-gf}
\end{equation}
For every \(n\ge0\),
\begin{equation}
 \Pr_{x_0}(\tau_b\le t,\tau_b<\tau_D,Z_{2n}>0)
 =H_b(t)\bigl[1-G^{\circ n}(0)\bigr],
 \label{eq:branching-time}
\end{equation}
where \(G^{\circ0}(0)=0\). In the law started from \(b\), the
infinite descendant lineage exists with positive probability if and only
if \(m>1\). From the passive precursor it requires both \(p_b>0\) and
\(m>1\). Let \(q\) be the smallest solution of \(G(q)=q\) in \([0,1]\). The joint probability of formation and indefinite continuation is exactly
\begin{equation}
 \Pr_{x_0}(\tau_b<\tau_D,\ Z_n>0\text{ for every }n)
 =p_b(1-q).
 \label{eq:branching-persistence}
\end{equation}
The expected numbers of active descendants and of completed, funded revisions of copied constraints are
\begin{equation}
 \E_b Z_{2n}=m^n,\qquad
 \E_b Z_{2n+1}=\lambda_0m^n,\qquad
 \E_b N_{\rm rev}(2n)=
 (\lambda_0+m)\sum_{k=0}^{n-1}m^k,
 \label{eq:branching-revision-count}
\end{equation}
where \(N_{\rm rev}(2n)\) counts completed descendant revisions during
the first \(2n\) generations, not the initial seed assembly.
For \(m\le1\), \(q=1\) and the descendant lineage dies out almost
surely after formation. For \(m<1\), its expected number of completed
two-generation periods before extinction is at most \(1/(1-m)\).
If \(p_b>0\) and \(m>1\), the conditional distribution of the seed formation time
given indefinite descendant continuation equals its distribution given
seed formation. In particular, its conditional mean is the value in
\eqref{eq:countable-birth-time} when finite.
\end{thm}
\begin{proof}\label{loc:core-family-126}
An initial type-\(0\) apparatus in regime \(0\) has
\(N_0\sim\operatorname{Poisson}(\lambda_0)\) type-\(1\) children.
Each of these independently has
\(\operatorname{Poisson}(\lambda_1)\) type-\(0\) children in the next
regime. Conditional on \(N_0\), the generating function of the total
type-\(0\) grandchildren is
\(\exp\{N_0\lambda_1(s-1)\}\). Averaging over \(N_0\) gives
\eqref{eq:branching-gf}. Differentiating at \(1\) gives \(m\).
The even-generation counts therefore form an ordinary Galton--Watson
process with generating function \(G\). By independent branching,
\(\Pr(Z_{2n}=0\mid b)=G^{\circ n}(0)\), proving
\eqref{eq:branching-time} by the strong Markov property at \(\tau_b\).

The sequence \(G^{\circ n}(0)\) increases to the smallest fixed point
\(q\) of \(G\). If either \(\lambda_z=0\), then \(G\equiv1\), so
extinction occurs at or before two generations and \(q=1\).
Otherwise \(G\) is strictly convex on \([0,1]\),
\(G(0)>0\), and \(G(1)=1\). If \(m\le1\), convexity places its graph
strictly above \(s\) for every \(s<1\), so \(q=1\). If \(m>1\), then
\(G(s)<s\) immediately to the left of \(1\), while \(G(0)>0\).
Strict convexity gives a unique fixed point \(q\in(0,1)\). Because an
empty even generation means the whole genealogy has ended,
\(1-q\) is the indefinite-lineage probability conditional on \(b\).
Every parent has finitely many completed offspring almost surely, so
the material genealogy is a locally finite rooted tree. On the event
that every generation is nonempty, K\"onig's lemma gives an infinite
ancestor--descendant ray. Because each parent overlaps with its
protected offspring before expiring, that ray retains a nonempty
organisational descendant at every intermediate physical event and
carries infinitely many paid route revisions. This proves that the
branching survival event is continuity of the same descendant lineage,
not merely a sequence of unrelated apparatuses. The fixed-point argument
and strong Markov decomposition prove \eqref{eq:branching-persistence}.
For \(m<1\), Markov's
inequality gives \(\Pr(Z_{2n}>0\mid b)\le\E_b Z_{2n}=m^n\).
Iterated conditional means give
\(\E_b Z_{2n}=m^n\) and
\(\E_b Z_{2n+1}=\lambda_0m^n\). Each completed offspring accounts for one funded revision of a copied constraint, so summing the expected odd- and
even-generation offspring counts proves
\eqref{eq:branching-revision-count}.
Summing these tail probabilities bounds the expected number of
completed two-generation periods by \(\sum_{n\ge0}m^n=1/(1-m)\).
The branching outcome depends on the precursor only through the fixed
entry state \(b\). Conditioning on that outcome therefore does not
change the conditional formation-time law.
\end{proof}

The threshold predicts a transition in persistence for this reproductive class. If it is impossible to restore the consumed
reviser in regime \(z\), no daughter qualifies in that generation.
Thus \(\lambda_z=0\) immediately, \(m=0\), and the alternating
lineage ends within two generations of entry. Positive work supply alone
does not guarantee \(m>1\): the combined processes of funded copying, constraint revision and inheritance must produce enough viable descendants. Conversely,
\(m>1\) permits positive lineage survival without a finite safe closed
class. Indeed, each finite positive population has a strictly positive probability of producing no offspring at all. This theorem establishes continuity of a material
genealogy, not survival of any one individual and not an origin law for
all reproductive chemistry. The generating-function threshold is standard in branching theory. Its application here links the measured work expenditure and material ancestry of each descendant to the regeneration of its revision machinery.

\subsection{Finite networks of inherited transition types}\label{ext:11350}

Alternation between two regimes is one possible transition pattern in a larger class of material descendant lineages. Fix \(d<\infty\) locally encountered
regime types. At a cohort boundary, a parent of type \(i\) uses its own
fuel-paid assembly, revision, and regeneration channels to produce
independent numbers \(N_{ij}\sim\operatorname{Poisson}(\lambda_{ij})\)
of protected type-\(j\) descendant cores. Every completed daughter has
an organisational ancestry edge from that parent. It begins with an
installed, stable off-mode coupler \(c=\mathrm{off}\), distinct from the
absence of a coupler \(c=\bot\). Diagnostic clamps verify that the
off-mode and operative \(c=j\) modes induce different process generators.
The parent uses an internal, fuel-paid channel to switch
\(\mathrm{off}\to j\) before daughter activation, consuming a reviser
component that the daughter later regenerates through its own funded
maintenance chemistry. Thus each completed edge includes an actual
constraint revision, even when parent and daughter have the same type.
The parent expires after an overlap interval, so persistence is through
material descendants rather than a durable label. Distinct parents'
daughter vectors are independent conditional on their types, and the
local environments encountered by different daughters are independent
as specified by these offspring laws. A single shared global random
environment would require a different branching model.

Let \(\Lambda=(\lambda_{ij})_{1\le i,j\le d}\) be irreducible with
positive spectral radius \(\rho\). Let
\[
 G_i(\mathbf s)=
 \exp\!\left(\sum_{j=1}^d\lambda_{ij}(s_j-1)\right),
 \qquad \mathbf s\in[0,1]^d,
\]
and write \(G^{\circ n}\) for composition. Let
\(B=\{b_1,\ldots,b_d\}\) be the assembled-seed target and
\(T_B=\inf\{t:X_t\in B\}\). The first assembled seed has type \(i\)
with subprobability birth-time law
\(H_i(t)=\Pr(T_B\le t,X_{T_B}=b_i,T_B<T_D)\). The postbirth offspring
law is the stated law from that reached seed state. This first-entry
definition does not count a later type switch as a second independent
origin.
Throughout, conditional on the full parental history, the joint offspring law is the product of the stated kernels. Unbounded physical duration additionally requires that generations do not accumulate in finite time.

\begin{thm}[Finite-type material-lineage threshold]\label{loc:core-family-231}
\label{thm:finite-type-lineage}
The probability that the descendant population of a type-\(i\) seed is
nonempty in cohort \(n\) is exactly
\[
 1-\bigl(G^{\circ n}(\mathbf0)\bigr)_i.
\]
Its probability of an infinite material descendant lineage is
\(1-q_i\), where \(\mathbf q=\lim_{n\to\infty}G^{\circ n}(\mathbf0)\)
is the least fixed point of \(G\). This probability is positive for
every seed type if and only if \(\rho(\Lambda)>1\). More explicitly,
if \(v>0\) is a right Perron vector and \(\rho>1\), then any
\[
 0<\varepsilon\le
 \min_i\left\{\frac{1}{2v_i},
                    \frac{\rho-1}{\rho^2v_i}\right\}
\]
gives \(1-q_i\ge\varepsilon v_i>0\).
If each cohort lasts at most \(\tau\), the joint probability that
the first seed is of type \(i\) and forms by \(t\), and that a
nonempty \(n\)-th descendant cohort is reached by \(t+n\tau\), is
\[
 H_i(t)\left[1-\bigl(G^{\circ n}(\mathbf0)\bigr)_i\right].
\]
The probability of first seed formation of this type by \(t\) followed by an infinite
material descendant lineage is \(H_i(t)(1-q_i)\). On that event,
some infinite ancestral ray carries infinitely many completed,
fuel-paid daughter-assembly and route-revision events.
\end{thm}
\begin{proof}\label{loc:core-family-260}
Conditioning on the first cohort gives the multitype extinction
recursion \(\mathbf q^{(0)}=\mathbf0\) and
\(\mathbf q^{(n+1)}=G(\mathbf q^{(n)})\). Monotonicity and continuity
give a limit fixed point. Comparison with any other fixed point proves
it is least. The event of eventual extinction is the increasing union of
finite-cohort extinction events because each parent has finitely many
daughters almost surely.

If \(\rho\le1\) and a fixed point \(\mathbf q\ne\mathbf1\) existed,
put \(w_i=1-q_i\). Irreducibility propagates positivity so \(w_i>0\)
for every \(i\). The Poisson fixed-point equation gives
\(w_i=1-e^{-(\Lambda w)_i}<(\Lambda w)_i\). Multiplying by a
positive left Perron vector \(\ell\) yields
\(\ell^\top w<\rho\ell^\top w\le\ell^\top w\), a contradiction.
Thus \(\mathbf q=\mathbf1\).

If \(\rho>1\), take a positive right Perron vector \(v\), so
\(\Lambda v=\rho v\). The inequality \(e^{-x}\le1-x+x^2/2\)
and the displayed choice of \(\varepsilon\) give
\(G_i(\mathbf1-\varepsilon v)
 \le1-\varepsilon\rho v_i+
       \varepsilon^2\rho^2v_i^2/2
 \le1-\varepsilon v_i\) for every \(i\).
Since \(G\) is monotone and
\(\mathbf q^{(0)}\le\mathbf1-\varepsilon v\), induction gives
\(\mathbf q\le\mathbf1-\varepsilon v\). The quantitative survival
bound follows.

The first-entry strong Markov property fixes the type-\(i\) offspring
law after seed formation. Multiplying the conditional cohort
probability by \(H_i(t)\) gives both joint formulas. Every individual
has finitely many offspring almost surely. On nonextinction, the
locally finite descendant tree has an infinite ray by K\"onig's
lemma. Each edge of that ray is a paid material production and
revision event by construction, proving the last claim.
Sum over the mutually exclusive first types for an untyped seed. The deadline concerns reaching a nonempty cohort. Its composition may change again before that deadline.

There is also a two-sided estimate. Let $s_\rho$ be the survival probability for a single-type process with Poisson offspring of mean $\rho$. This is the largest fixed point of $f(s)=1-e^{-\rho s}$ on $[0,1]$. Then
\[
 s_\rho v_i/\max_j v_j\le 1-q_i\le \min\{1,s_\rho v_i/\min_j v_j\}.
\]
The lower vector is a subsolution by concavity of $f$ between $0$ and $s_\rho$, hence lies below the greatest survival fixed point by monotone iteration. For the upper bound, maximise $w_k/v_k$ over $k$, where $w=\mathbf1-\mathbf q$. Then $(\Lambda w)_k\le\rho w_k$ and $w_k\le f(w_k)$, so iteration gives $w_k\le s_\rho$. Use $w_i\le w_k v_i/v_k$. Constant positive row sums give equality with a constant Perron vector.
\end{proof}

The threshold is a property of the specified material offspring law,
not a universal scalar law for all reaction networks. Independent
daughter environments and enough physically accessible fuel for each
paid birth are explicit assumptions. Neither follows from the matrix
alone. The theorem allows any finite number of regime types. The transition graph may include cycles, branching and
nonalternating sequences along different descendant lines.

\subsection{A shared fluctuating environment across all descendants}\label{ext:11466}
\label{sec:shared-environment-lineage}

The finite-type theorem assigns daughter environments independently.
Many physical transitions instead affect every descendant at once.
Here one global regime \(Z_n\) is drawn independently at each cohort
boundary from a fixed finite distribution \(\pi\), and all parents in
cohort \(n\) encounter that same regime. Each protected daughter is
assembled with an installed off-mode coupler and a fuel-paid reserve.
At the next regime boundary, a specified deterministic, safe, internal setup phase of duration \(\delta>0\) switches that coupler into the
operative route for any next regime, consumes a reviser component,
and restores the component from accepted fuel while retaining
parental ancestry. Every counted daughter completes this phase
before joining the next active cohort, so the switch does not thin
the offspring count. This guaranteed setup is a physical
premise. The branching result does not assume that arbitrary
chemistry has it.

Conditional on the entire regime sequence and the reproductive history up to cohort \(n\), the offspring counts of all current parents have the product of the specified geometric laws for \(z=Z_n\). Thus each parent uses fresh randomness, also across generations. Its completed, fuel-paid protected descendants have count
\(N_z\in\{0,1,\ldots\}\) of mean \(m_z\in(0,\infty)\), so
\[
 g_z(s)=\mathbb E[s^{N_z}\mid Z_n=z]
       =\frac{1}{1+m_z(1-s)}.
\]
Let a cohort have a reproduction interval
\(\tau_b>0\) followed by the setup interval \(\delta\), and put
\(\tau=\tau_b+\delta\). One physical realisation within the
reproduction interval samples
an independent catalytic activity
\(\Lambda_z\sim\operatorname{Exp}(\tau_b/m_z)\), with the argument
denoting the rate parameter, for each parent and then
runs a Poisson process of daughter births, each funded by a fuel packet, at rate
\(\Lambda_z\) for that reproduction interval. Mixing the Poisson law over this
activity gives the displayed geometric law. Every birth accepts
its own fuel packet and passive feedstock, pays assembly work, and
charges the daughter's reserve for its later route installation.
Waste is exported. The funded switch from the off-mode to the operative route occurs in the
declared setup phase before the next cohort begins.
Indeed, with \(r_z=\tau_b/m_z\), the mixture over rates has generating function
\[
 \mathbb E_{\Lambda_z}
   [e^{-\Lambda_z\tau_b(1-s)}]
 =\frac{r_z}{r_z+\tau_b(1-s)}
 =\frac{1}{1+m_z(1-s)}.
\]
The activity draw is a specified material fluctuation,
not a selection step that recognises a model. Fuel packets accepted from the chemostat can fund each birth directly, so the number of offspring need not be bounded by the parent's finite work store. The parent expires after an interval of coexistence with its daughters, and each daughter has a required
organisational production edge from the parent.

Let \(B\) be the assembled-seed target and
\(H_B(t)=\Pr(T_B\le t,T_B<T_D)\) its reaction-derived first-entry
law. After seed formation, suppose the future iid global regimes and all randomness used for reproduction, including the activity draws and birth clocks in this realisation, are independent of the precursor path. Write
\[
 M_0=1,\qquad M_k=\prod_{j=0}^{k-1}m_{Z_j}\quad(k\ge1),
 \qquad \mu=\mathbb E_\pi[\log m_Z].
\]

\begin{thm}[Exact shared-environment lineage law]\label{loc:core-family-377}
\label{thm:shared-environment-lineage}
Starting from one seed and conditional on a realised regime sequence
\(Z_0,Z_1,\ldots\), the probability of at least one descendant in
cohort \(n\) is exactly
\begin{equation}
 S_n(Z)=
 \left(\sum_{k=0}^{n}M_k^{-1}\right)^{-1}.
 \label{eq:shared-environment-finite}
\end{equation}
In particular, with \(M_{\min,n}=\min_{0\le k\le n}M_k\),
\[
 \frac{M_{\min,n}}{n+1}\le S_n(Z)\le M_{\min,n}.
\]
Thus the minimum cumulative mean over prefixes of the regime sequence determines cohort survival up to a factor of \(n+1\).
The probability of an infinite descendant lineage conditional on
the entire regime sequence is
\begin{equation}
 S_\infty(Z)=
 \left(\sum_{k=0}^{\infty}M_k^{-1}\right)^{-1},
 \label{eq:shared-environment-infinite}
\end{equation}
with reciprocal of an infinite sum interpreted as zero. In the
finite-regime iid class above, \(S_\infty(Z)>0\) for almost every
regime sequence if and only if \(\mu>0\). If \(\mu\le0\), extinction
occurs almost surely even when the arithmetic mean
\(\mathbb E_\pi[m_Z]\) exceeds one.

The joint probability that the seed forms by physical time \(t\)
and a nonempty \(n\)-th cohort is reached by \(t+n\tau\) is
\[
 H_B(t)\,\mathbb E_\pi[S_n(Z)].
\]
The probability of seed formation by \(t\) followed by an infinite
material descendant lineage is
\(H_B(t)\,\mathbb E_\pi[S_\infty(Z)]\). On that event a material ancestral ray crosses infinitely many paid cohort transitions. For an iid regime law with at least two distinct values of positive probability, infinitely many actual changes also occur almost surely. Disjoint pairs differ with the same positive probability and are independent. A one-value law gives no such changes.

\end{thm}
\begin{proof}\label{loc:core-family-416}
For a fixed regime sequence, let \(q_{i,n}\) be the probability that
one individual in cohort \(i\) has no descendant in cohort \(n\).
Put \(q_{n,n}=0\). Conditional branching gives
\(q_{i,n}=g_{Z_i}(q_{i+1,n})\).
Writing \(s_{i,n}=1-q_{i,n}\), the geometric generating function
gives
\[
 s_{i,n}=\frac{m_{Z_i}s_{i+1,n}}
                  {1+m_{Z_i}s_{i+1,n}},
 \qquad
 \frac{1}{s_{i,n}}
       =1+\frac{1}{m_{Z_i}s_{i+1,n}}.
\]
Iterating backward from \(s_{n,n}=1\) proves
\eqref{eq:shared-environment-finite}. Every term in its reciprocal
sum is at most \(M_{\min,n}^{-1}\), and at least one term equals that
maximum, proving the displayed two-sided bound. The events of nonextinction
at cohort \(n\) decrease with \(n\), so their probabilities converge.
Monotone convergence of the reciprocal sum proves
\eqref{eq:shared-environment-infinite}. Each parent has finitely many
daughters almost surely, so nonextinction is equivalent to an
infinite material ancestral ray.

Let \(Y_j=\log m_{Z_j}\). Because the regime alphabet is finite,
the \(Y_j\) are bounded iid variables, and
\(\log M_k=\sum_{j<k}Y_j\). If \(\mu>0\), the strong law gives
\(\log M_k\ge \mu k/2\) for all sufficiently large \(k\)
almost surely, so the reciprocal series converges. If \(\mu<0\),
its terms eventually grow exponentially, so it diverges. If
\(\mu=0\) and \(Y_j=0\) almost surely, every term is one and it
diverges. Otherwise the bounded zero-mean increments have positive
variance. For each integer \(a>0\), the central limit theorem gives
\(\Pr(\log M_k\le-a)\to1/2\), hence the event that
\(\log M_k\le-a\) infinitely often has probability at least \(1/2\).
These events decrease with \(a\), so
\(\Pr(\liminf_k\log M_k=-\infty)\ge1/2\). The latter event is
unchanged by altering finitely many regime draws and is therefore a
tail event. Kolmogorov's zero--one law makes its probability one.
The reciprocal series consequently diverges in the critical case.
This proves the exact sign criterion.

By the stipulated independent postbirth law, multiply conditional
cohort survival by the first-entry probability \(H_B(t)\) and average
over future regimes. Every edge in an infinite ray is a paid,
descendant-supported daughter production and route-installation
event, so that ray preserves material continuity through the shared changes.
\end{proof}

For example, if regimes are equally likely with \(m_0=4\) and
\(m_1=1/4\), then \(\mathbb E[m_Z]=17/8>1\) but \(\mu=0\).
The lineage dies out almost surely. This shows why expected
offspring count alone is insufficient under shared transitions.
We use the generating-function criterion for branching processes in random environments \citep{birkner_bpre} to test whether a lineage can pay for its continuation through changes shared by all descendants. The threshold is exact for this fuel-funded subclass with geometrically distributed offspring counts. It does not assert that every environment
fluctuates independently or that every physical system has the
required reconfiguration path.

\section{Organisation, persistence and renewal in stochastic reaction networks}\label{ext:11631}
\label{sec:stochastic-network}
\label{sec:stochastic-extension}

Replacing the deterministic resource balances in Theorem~\ref{thm:renewable} by their expectations would miss individual paths on which the network exhausts its stock. We give an exact criterion for reaction networks with a finite decision state space.
Let $X$ consist of the finitely many reachable physical states or be an exact finite Markov representation of those states. States identified in the representation must agree on failure, available gates and the law of the next represented state under each gate. Preserve every observation and transaction relevant to later decisions and retain all work and material charges in the ledger. Cumulative fuel and waste counts can be omitted from $X$ when they have no such effect. A finite list of species and bounded capacities alone do not ensure finiteness. Even a single bounded real reserve can have infinitely many reachable values. Let $D\subseteq X$ be the absorbing set of material
failure states. A state may contain precursor species, stored usable work $e$, active
maintenance and revision stocks $(\mathbf q,\mathbf u)$, a routing constraint
$c$, and an external regime $z$. Initially all active stocks and routing
machinery may be absent. For the theorem below, $x$ is a \emph{fully observed
finite physical decision state}: every coordinate on which a gate can
condition is sensed by the system's own material apparatus, including any
regime coordinate used for routing. If a regime is hidden, one must instead
construct a sufficient finite sensor--memory information state or use a
partially observed process with a belief state, which need not be finite. The finite-state theorem gives the controller no access to the hidden variables themselves. At state $x$ only gates $a\in A(x)$ physically enabled
by its present components are admissible. A gate selects among reaction
channels with stoichiometric changes, positive propensities, imported fuel,
and exported waste. The resulting one-step transition kernel is $P_a(x,y)$.
The ledger charges every revision, repair, and model update to that same
physical process. The available actions are precisely the reaction gates that the network can implement in its current state.
Before a physical gate is assembled, $A(x)$ contains only the null reaction selection. No adaptive agent is present initially.
Put $S=X\setminus D$ and
$\tau_D=\inf\{t\geq0:X_t\in D\}$. All rates and transition probabilities
are time homogeneous, and $A(x)$ is finite and nonempty at each nonfailed state. A policy may use past observations and private randomness, with conditional next-state law $P_a(x,\cdot)$ given the history and chosen gate. For the recursion, give each failed state a single self-loop and set $v_n=0$ on $D$.

\begin{definition}[Local support for self-revision]\label{loc:core-family-509}
\label{def:local-stochastic-life}
An active state supports the local revision predicate \(R_{\rm loc}(x)\) when
its intrinsic positive-rate reaction graph has a finite safe,
same-lineage witness in which fuel is transduced, an indispensable
component is repaired, and a material constraint is revised at a
work cost so that the available uptake or repair reactions change.
At the end of that path, the required revision channel remains enabled
through internal restoration of any consumed or disabled reviser,
or through retention of a lossless reviser. This local witness does not address repeated challenges. Definition~\ref{def:v6-renewable-continuity} specifies renewable self-revising continuity for a declared challenge family. The probability of indefinite survival is a separate quantity.
\end{definition}

The channels in Definition~\ref{def:local-stochastic-life} must be internal. Replacement of a failed part by an external technician is inadmissible. Local support alone cannot establish basal living status. To determine whether the system can persist indefinitely, we examine the following sequence of safe sets. Define
$K_0=S$ and iteratively
\begin{equation}
K_{j+1}=\{x\in K_j:\exists a\in A(x)
       \text{ with }\operatorname{supp}P_a(x,\cdot)\subseteq K_j\},
\qquad K=\bigcap_{j\geq0}K_j.
\label{eq:stochastic-kernel}
\end{equation}
Because $S$ is finite, this descending sequence stabilises after at most
$|S|$ strict deletions. The operator depends directly on the supports of the physical reaction laws and includes arbitrary coupling among energy, damage, repair,
environment, and revision stocks.

\begin{thm}[Exact stochastic continuity theorem]\label{loc:core-family-541}
\label{thm:stochastic-kernel}
For the network above, with state-dependent selection restricted to physically
admissible gates:
\begin{enumerate}
\item There is a policy with $\Pr_x(\tau_D=\infty)=1$ if and only if $x\in K$.
An admissible stationary deterministic gate realises this guarantee on $K$.
\item The optimal probability of indefinite survival from any $x\in S$ is
\begin{equation}
v_\infty(x)=\sup_\pi\Pr_x^\pi(\tau_D=\infty)
 =\sup_\pi\Pr_x^\pi(\tau_K<\tau_D),
\label{eq:stochastic-reach-kernel}
\end{equation}
where $\tau_K$ is first entry into $K$. A stationary deterministic policy
attains the supremum. Consequently, indefinite survival has positive probability if and only if there is a physically admissible path of positive probability into $K$ that avoids failure, with every work-requiring step
paid on its ledger.
\item For each finite $n$, $v_n(x)=\sup_\pi\Pr_x^\pi(\tau_D>n)$ is computed
without an immortality assumption by $v_0=1_S$ and
\begin{equation}
v_{n+1}(x)=1_S(x)\max_{a\in A(x)}\sum_yP_a(x,y)v_n(y),
\qquad v_n\downarrow v_\infty.
\label{eq:stochastic-finite-survival}
\end{equation}
For a fixed policy $\pi$, its expected time to failure is the tail sum
$\mathbb E_x^\pi[\tau_D]=\sum_{n\geq0}\Pr_x^\pi(\tau_D>n)$.
If $K=\varnothing$, there is a uniform positive lower bound on the probability of failure within a finite horizon under every policy, and every expected lifetime is finite.
\end{enumerate}
\end{thm}
\begin{proof}\label{loc:core-family-572}
The sets $K_j$ are the states from which a controller can keep all possible
one-step successors in $K_{j-1}$. On the stabilised set, choose for each state
a gate whose entire transition support stays in $K$. Induction gives
almost-sure safety. Conversely, if $x\notin K$, let its removal rank be the
first $j$ for which $x\notin K_j$. Every gate then has a positive-probability
successor of lower rank or in $D$. Since the sets of states and admissible gates are finite, the smallest positive transition probability
$\epsilon$, including transitions into $D$, is strictly positive. Following
rank-decreasing transitions reaches $D$ within at most $|S|$ steps with
conditional probability at least $\epsilon^{|S|}$ under \emph{any} policy.
Thus safety cannot have probability one outside $K$.

The same uniform rank-descent bound shows that the probability of remaining
in $S\setminus K$ for $m|S|$ steps without reaching $K$ or $D$ is at most
$(1-\epsilon^{|S|})^m$. On an infinite surviving trajectory, $K$ must
therefore be reached almost surely. This proves that survival probability
under any policy is no greater than the probability of reaching $K$ before
$D$. Conversely, any policy can switch to a support-closed gate
at the first visit to $K$. This preserves survival on every such
successful entry and gives \eqref{eq:stochastic-reach-kernel}.

First-step conditioning and backward induction give
\eqref{eq:stochastic-finite-survival} at finite horizons. The values
$v_n$ decrease and are bounded below by zero. Write $v$ for their
limit. The finite sums and finite maximum commute with this limit,
so $v$ satisfies the same Bellman equation. Choose at each safe
state a gate attaining the maximum for $v$. Starting with
$1_S\ge v$, induction under this stationary policy gives survival
probability through $n$ steps at least $v$ and at most $v_n$.
Continuity from above on the decreasing survival events shows
that its infinite survival probability equals $v$. The survival probability of every other policy is bounded above by each $v_n$, hence by $v$. This proves
attainment and $v_n\downarrow v_\infty$. The same policy attains
the reachability optimum, since its survival probability cannot
exceed its probability of reaching $K$ before $D$. A positive
hitting probability entails a positive finite path, and following
such a path gives a positive chance of entering $K$.
The tail-sum identity follows by summing the indicators of
$\{\tau_D>n\}$ and taking expectations. If $K=\varnothing$ and
$L=|S|>0$, then, conditional on any surviving history, failure
within the next full block of $L$ steps has probability at least
$\epsilon^L$. Iteration gives
\[
 \Pr_x^\pi(\tau_D>mL)\le(1-\epsilon^L)^m,\qquad
 \mathbb E_x^\pi[\tau_D]\le L/\epsilon^L .
\]
The expectation bound follows by grouping the tail sum into
blocks of $L$ terms.
\end{proof}

The safety and reachability conclusions apply also to a finite continuous-time reaction network with
bounded total rates and state-dependent physically realised gates.
For each fixed state-dependent gate, uniformise its generator $Q$ at a rate
$\Lambda$ above every exit rate and use $P=I+Q/\Lambda$. The Poisson clock introduces self-loops but preserves the event of ever hitting
material failure. The clock has finitely many rings in each bounded interval and infinitely many over unbounded time almost surely. Even allowing a gate choice at every ring gives an optimum attained by a stationary selector, which needs no change of gate at a virtual self-loop. Thus the same values are attainable with decisions at physical transitions alone. The discrete tail sum counts steps. Physical mean lifetime is the integral of the physical-time survival function. If a proposed
controller can alter gates between physical jump opportunities, those gate
changes and their work costs must be included as reaction channels rather
than treated as free choices at virtual uniformisation self-loops. Cumulative
fuel and waste remain in the physical ledger even when omitted from the
finite decision state.

The maximisation in this theorem is a feasibility statement over gates that
are already physically implementable at a state. It does not equip a precursor with an optimiser. For an autonomous reaction network with a
fully specified assembled gate, enlarge $x$ to include that gate's material
configuration and give each microstate its actual reaction kernel. Then
$A(x)$ is a singleton. A physical lineage can implement an abstract policy with several gates only when its selector is itself assembled, maintained,
and charged to the ledger. The reaction-assembly and model-assembly results
in this paper give such construction conditions for specified grammars.

\begin{prop}[Necessary renewal flows in any safe switching class]\label{loc:core-family-634}
\label{prop:stochastic-renewal-flow}
Fix a stationary gate on a finite closed recurrent class $C\subseteq S$ with
stationary distribution $\eta$. On each transition write the bounded
resource increments, including cap spill, as
\begin{align}
\Delta e&=G-W_{\rm rev}-W_{\rm model}-W_{\rm run}
 -W_{\rm repair}-W_{\rm assemble}-W_{\rm loss}-\Sigma_e,\label{eq:stochastic-energy-ledger}\\
\Delta q_i&=A_i-D_i-\Sigma_{q_i},\qquad
\Delta u_j=B_j-R_j-D_j^{(u)}-\Sigma_{u_j},
\label{eq:stochastic-flow-ledger}
\end{align}
where all terms on the right are integrable nonnegative physical transaction amounts. Here
$G$ is work-equivalent delivered into the internal budget after immediate
external waste export. $A,B$ are maintenance and reviser regeneration,
$D$ is maintenance damage, $D^{(u)}$ records other causes of reviser inactivation, $R$
is reviser consumption in a constraint revision, $W_{\rm loss}$ excludes
the separately recorded cap spill, and $\Sigma$ is unused allocation
at a cap. Then
\begin{equation}
\overline G=\overline W_{\rm rev}+\overline W_{\rm model}
 +\overline W_{\rm run}+\overline W_{\rm repair}
 +\overline W_{\rm assemble}+\overline W_{\rm loss}
 +\overline\Sigma_e,\quad
\overline A_i=\overline D_i+\overline\Sigma_{q_i},\quad
\overline B_j=\overline R_j+\overline D_j^{(u)}
 +\overline\Sigma_{u_j}.
\label{eq:stochastic-renewal-balance}
\end{equation}
Bars denote expectation under $\eta$ and the reaction kernel. In particular,
if repeated constraint changes consume reviser component $j$ at positive
stationary rate, its replenishment has positive stationary rate. This forces positive endogenous regeneration when that is the only source of $B_j$.
These are necessary balances, not sufficient conditions for almost-sure
persistence. Support closure in Theorem~\ref{thm:stochastic-kernel} is the
exact additional condition.
\end{prop}
\begin{proof}\label{loc:core-family-670}
For any bounded state variable $r$ on a stationary finite Markov class,
$\mathbb E_\eta[\Delta r]=0$. Apply this identity to $e$ in
\eqref{eq:stochastic-energy-ledger} and to every $q_i$ and $u_j$
in \eqref{eq:stochastic-flow-ledger}, then rearrange. If
$\overline R_j>0$, then
$\overline B_j=\overline R_j+\overline D_j^{(u)}+\overline\Sigma_{u_j}>0$.
\end{proof}

For the deterministic regular vector-resource system \emph{under its
prescribed endogenous immediately matching gate}, give each possible next environmental regime positive conditional probability after every surviving history. Suppose first that the reachable state space is finite or has an exact finite representation as above. The core state $(E,\mathbf Q-\mathbf d,\mathbf U,c)$ belongs to $K$ precisely when the
renewable-revision startup and replenishment inequalities hold. If they
hold, the core is support closed. If one fails, a finite sequence of alternating regimes causes failure from the core state under that gate. Every such word has positive
probability under full support, so the core state cannot belong to $K$. If the reaction
network offers additional admissible repair routes or policies, one must
recompute $K$ and the original componentwise inequalities need no longer be necessary.
Thus the closed-form threshold is a special case of the general
network theorem in this finite setting. For arbitrary real-valued stocks without such a representation, the same core equivalence follows directly from Theorem~\ref{thm:renewable}. Every word is safe when the inequalities hold, and a finite failing word otherwise has positive probability. Here the equivalence concerns almost-sure safety under the prescribed gate. No finite stabilisation or uniform rank estimate is needed. In a finite representation,
\eqref{eq:stochastic-kernel} supplies the exact criterion when reaction
topology, alternative repair paths, and stochastic outcomes make a simple
vector inequality unavailable.

A rare catastrophic transition illustrates why local revision capacity need not guarantee indefinite survival. Add an independent $1/100$ chance per epoch of irreversible
loss of an indispensable component to an otherwise self-repairing,
reviser-regenerating core. Its safe renewal reactions and local organisation
remain. The chance of surviving ten epochs is $(99/100)^{10}$, and the mean
lifetime under this hazard is $100$ epochs. The probability of surviving
forever is zero, so the core lies outside $K$. Conversely, a raw precursor that enters
a support-closed revisable core with probability $1/2$ and otherwise
disperses has $v_\infty=1/2$, not one.

\section{Information and selection under fixed physical laws}\label{ext:11863}
\label{sec:fixed-law-witness}

\begin{thm}[Information required by safe endogenous revision]\label{loc:core-family-707}
\label{thm:info-bound}
Let \(\Theta\) be uniform on \(n\geq2\) physically distinct challenge
states, each with a distinct unique safe revision action \(a(\Theta)\).
The controller chooses among those \(n\) actions using material decision
state \(M\) and independent internal randomisation, so
\(\Theta\to M\to A\) is a Markov chain for its selected action \(A\).
Assume the challenge is survived if and only if \(A=a(\Theta)\).
If its survival probability is at least \(1-\varepsilon\), with
\(0\leq\varepsilon\leq1-1/n\), then, in bits,
\begin{equation}
 I(M;\Theta)\geq \log_2 n-h_2(\varepsilon)
                 -\varepsilon\log_2(n-1),
 \label{eq:info-bound}
\end{equation}
where \(h_2\) is binary entropy. In particular, certain survival
requires \(\log_2 n\) bits about the identity of the safe action.
The theorem requires relevant information but does not by itself
require an explicit counterfactual self-model.
\end{thm}
\begin{proof}\label{loc:core-family-727}
Invert the distinct action labels to form the estimate
\(\widehat\Theta=a^{-1}(A)\). The survival premise makes its error
probability \(p=\Pr(\widehat\Theta\ne\Theta)\leq\varepsilon\).
Fano's inequality gives
\(H(\Theta\mid\widehat\Theta)
 \leq h_2(p)+p\log_2(n-1)\).
The right side is increasing for \(p\leq1-1/n\), so it is at most
\(h_2(\varepsilon)+\varepsilon\log_2(n-1)\).
Data processing for \(\Theta\to M\to A\to\widehat\Theta\)
gives \(I(M;\Theta)\geq I(\widehat\Theta;\Theta)\).
Since \(H(\Theta)=\log_2 n\), the displayed bound follows.
\end{proof}

The information bound alone does not establish that a model can form. The same open resource dynamics supply a more specific selection condition. Let \(X,Y\) be independent uniform \(n\)-valued physical diagnostic signals and let the next regime be \(Z=(X+Y)\bmod n\). Each signal alone is independent of \(Z\), but the pair fixes it. Let each epoch begin at a core state whose first wrong routing operation disables an indispensable maintenance component, so the unique safe action is to install \(c=Z\) before operating. For a focal lineage among \(n\) lineages with regimes assigned by an unknown uniform permutation, a further identifying observation binds the predicted regime and resource state to that lineage. These challenge laws are stipulated physical environments, not externally imposed rewards.

\begin{thm}[Conditional selection of a funded, unified, self-indexed controller]\label{loc:core-family-743}
\label{thm:model-emergence}
In the challenge class just described, suppose a finite architecture \(U\) is physically assemblable with positive probability and writes the exact register \eqref{eq:selfmodel} for its own lineage after every new diagnostic. At each challenge from the specified ready state, its routing rule reads the focal lineage's next regime from that record and installs the corresponding mode before operating. In the regular class of Theorem~\ref{thm:renewable}, if the resource parameters including \(\mu_U\) satisfy \eqref{eq:startup-condition}--\eqref{eq:renewal-condition}, then conditional on starting with this architecture in the ready state, survival has probability \(1\) through every finite sequence of these challenges. A controller restricted to one diagnostic chosen before seeing either current signal, a stale register with no new informative input or bypass across independent epochs, or an unindexed model given only the unordered lineage-regime assignment succeeds with probability at most \(1/n\) per independently redrawn challenge and at most \(n^{-N}\) through \(N\) challenges. These restrictions apply to all information available at the decision, including after conditioning on previous successes. If the probability that a randomly sampled initial lineage has architecture \(U\) is \(w_U>0\), and all other lineages have one of these restricted architectures, then the probability that this initially sampled lineage has \(U\), conditional on survival through \(N\) independent challenges, is at least
\begin{equation}
 \frac{w_U}{w_U+(1-w_U)n^{-N}}\longrightarrow1.
 \label{eq:model-selection}
\end{equation}
If \(\mu_U\) violates the renewable-work condition, accurate prediction alone does not guarantee indefinite persistence. Thus endogenous material assembly, relevant information, and affordable continued model work are jointly required for this route to model emergence.
\end{thm}
\begin{proof}\label{loc:core-family-752}
The pair \((X,Y)\) fixes \(Z\), so \(U\) selects the unique compatible revision for the focal lineage. Its register is recomputed at each challenge, and Theorem~\ref{thm:renewable} replenishes the work and revision components that pay for this use. For any one signal, \(Z\) remains uniform after conditioning on that signal. No selected action has success probability above \(1/n\). A stale register refers to the previous independent regime and has the same bound. Under a uniform permutation of regimes among lineages, an unindexed record is symmetric under exchange of lineage labels, so its fixed guess for the focal lineage is correct for exactly $(n-1)!$ of the $n!$ assignments. Conditioning successively on the surviving past gives the bound \(n^{-N}\). Bayes' rule applied to the randomly sampled lineage gives \eqref{eq:model-selection}. It is a conditional probability, not a deterministic guarantee about a finite sample of lineages. Failure of the work condition invokes the repeated-switch obstruction in Theorem~\ref{thm:renewable} even when the predicted action is always correct.
\end{proof}

A compact reflex circuit or lookup device that carries the same relation and focal index could match the actions of this model. Finite observations of behaviour cannot settle the internal representation, as Proposition~\ref{prop:no-behavioral-model-certificate} makes precise. This theorem conditions on an assemblable controller. Theorem~\ref{thm:endogenous-model-appearance} derives positive-probability assembly from generic paid primitives, and Corollary~\ref{cor:catalytic-birth-to-model} links the passive precursor to model formation. The funded internal-register intervention in Theorem~\ref{thm:funded-self-swap} tests the register's causal role while holding the physical plant fixed.

\phantomsection\label{sec:finite-witness-details}

\section{A general path theorem for self-revising viability}\label{ext:11923}

Consider a finite constraint graph \(G=(\C,E_G)\). An edge \(c\to c'\) is an internal, material revision costing \(\rho(c,c')>0\). After a permanent change to regime \(z\in\C\), one edge or a hold may be chosen before each maintenance operation. The edges available at a configuration are fixed, subject to payment and viability. Suppose a match \(c=z\) makes both reserve and integrity nondecreasing and a mismatch removes fixed amounts \(\delta_e,\delta_q>0\) each period. A failed state with \(e\leq0\) or \(q\leq0\) cannot be restored by a later operation. Caps on reserve and integrity do not matter before the first matching operation because all preceding operations are mismatches.

\begin{thm}[Exact revision-path criterion]\label{loc:core-family-764}
\label{thm:path}
Let \(c_0\ne z\) and let \(d\geq0\) be an integer. After \(d\) compulsory mismatched hold periods, there exists a lineage-preserving revision policy that survives indefinitely if and only if there is a simple graph path
\(\pi=(c_0,c_1,\ldots,c_k=z)\) such that
\begin{align}
 e_0&>\sum_{j=1}^{k}\rho(c_{j-1},c_j)
              +(d+k-1)\delta_e,\label{eq:path-energy}\\
 q_0&>(d+k-1)\delta_q.\label{eq:path-integrity}
\end{align}
The first matching operation follows the final revision. The system can realise its gains only if \eqref{eq:path-energy}--\eqref{eq:path-integrity} have kept the system viable up to that point.
\end{thm}
\begin{proof}\label{loc:core-family-775}
For sufficiency, hold for \(d\) steps and traverse the path one edge per step. The first \(d+k-1\) operations mismatch. Immediately before the first matching operation, the remaining reserve equals the initial reserve less all revision costs and mismatch losses, and integrity is the initial integrity less all mismatch losses. Both are positive by \eqref{eq:path-energy}--\eqref{eq:path-integrity}. Earlier prefixes incur smaller nonnegative losses, so both stocks remain positive throughout. The final and all subsequent operations match \(z\), making both quantities nondecreasing.

For necessity, an indefinitely safe trajectory must first enter configuration \(z\): otherwise the system loses at least \(\delta_q\) units of its finite integrity stock every period and eventually fails. Consider the revision walk up to its first arrival at \(z\). Holds and cycles before that arrival supply no matched-operation gain, but incur nonnegative work and positive mismatch damage. Removing such holds and cycles yields a simple path that requires no more energy or integrity than the original walk. The requirement that both stocks remain positive just before the first matching operation is exactly \eqref{eq:path-energy}--\eqref{eq:path-integrity}. Thus some simple path obeys both inequalities.
\end{proof}

The two inequalities give the \emph{joint} energetic and structural cost of a transition under these material rules. A longer route may require less work for revision and still cost more integrity. Varying the available resources can therefore reverse which route succeeds.

\section{Revision with two configurations}\label{ext:11947}

In the two- and three-configuration examples, reserve and integrity
are integer stocks and the delay \(d\) counts whole periods.
We set \(\mu_t=0\) to isolate the effects of revision and information.
For integer stocks, a strict guard \(x>b\) becomes
\(x\ge\lfloor b\rfloor+1\). Section~\ref{sec:model-cost} then derives the budget threshold when the system pays for its model.

The first construction has configurations and regimes \(c,z\in\{0,1\}\), reserve cap \(10\), integrity cap \(6\), and revision cost \(3\). A matching operation has net transition
\((e,q)\mapsto(\min(10,e+2),\min(6,q+1))\), while a mismatch has
\((e,q)\mapsto(e-1,q-1)\). These net increments include the ongoing operation and repair accounting. Revision work is paid immediately before either operation. The configuration specifies the installed coupling between repair and harvesting.

Suppose the regime changes permanently from \(0\) to \(1\) while \(c=0\). Applying Theorem~\ref{thm:path} with one revision edge after \(d\) mismatched periods gives the exact threshold
\begin{equation}
 e_0\geq d+4,\qquad q_0\geq d+1.
 \label{eq:binarythreshold}
\end{equation}
The fixed configuration eventually fails from every finite initial state. Equation~\eqref{eq:binarythreshold} proves a nonempty transition frontier. The state \((e,q,c)=(4,1,0)\), for example, survives by immediate revision but dies if it waits one period.

\begin{prop}[Binary finite-state count]\label{loc:core-family-798}
Among the \(10\cdot6=60\) positive initial reserve--integrity states, the numbers surviving indefinitely under revision delays \(d=0,1,2,3,4,5\) are respectively
\[
 42,\quad30,\quad20,\quad12,\quad6,\quad2.
\]
With \(c=0\) fixed, none survives indefinitely after the regime change.
\end{prop}
\begin{proof}\label{loc:core-family-805}
For each \(d\), count the integer pairs satisfying \eqref{eq:binarythreshold} and \(1\leq e_0\leq10\), \(1\leq q_0\leq6\):
\((10-d-3)(6-d)\) for \(0\leq d\leq5\). A fixed mismatch removes one integrity unit every period.
\end{proof}

Even with the same initial readings, a delay in revision can therefore rule out continued operation.

\section{What two signals reveal together}\label{ext:11976}

Two sensors can each be accurate and individually uninformative about the regime. The relationship between their readings can still reveal it exactly.

\begin{thm}[Joint evidence with uninformative parts]\label{loc:core-family-816}
\label{thm:joint}
Let the next environmental regime \(Z\) be uniform on \(\{0,\ldots,n-1\}\), where \(n\geq2\). Draw \(X\) uniformly from the same set independently of the regime and any prior history and set \(Y=Z-X\pmod n\). Suppose, before any potentially lethal operation, the system must choose one of \(n\) available constraint actions \(a_0,\ldots,a_{n-1}\), with \(a_z\) the unique safe action in regime \(z\). A joint-observation controller can survive that transition with probability \(1\). Every controller whose decision is measurable with respect to \(X\) alone or \(Y\) alone has survival probability at most \(1/n\). A controller that performs Bayesian updating from the product of the true conditional marginals has the same bound if it chooses solely from that factorised posterior.
\end{thm}
\begin{proof}\label{loc:core-family-820}
The pair determines \(Z=(X+Y)\bmod n\), so the joint controller chooses \(a_Z\). For any \(z\), \(\Prb(X=x\mid Z=z)=1/n\), and the same holds for \(Y\). Hence \(Z\) remains uniform after observing either part. It also remains uniform under their product likelihood \(1/n^2\). For any action chosen from such an observation, exactly one of the \(n\) equally likely regimes is safe. Randomisation cannot improve the linear average of the deterministic actions.
\end{proof}

\begin{remark}[Joint evidence and internal representation]\label{loc:core-family-824}
The result proves that relational evidence is causally relevant under the specified transition. An arbitrary circuit that computes \(X+Y\bmod n\) also uses that joint relation and can equal the joint controller's one-step performance. A single task cannot prove that the circuit has an ongoing, unified self-model. The architectural claim requires tests of the internal operations. Any claim about experience also requires a psychophysical premise.
\end{remark}

In the first binary example, \(n=2\), the observation is the parity relation \(Z=X\oplus Y\), and the initial state is \((e,q,c)=(4,1,0)\). A wrong first operation sets integrity to zero. Exact enumeration gives a survival probability of \(1\) with both signals and a maximum of \(1/2\) with either marginal alone or with the factorised posterior. The difference arises from the information available when the action is chosen. Neither rule requires training.

\begin{prop}[Binary recurrent continuity]\label{loc:core-family-830}
\label{prop:binary-recurrent}
Begin at \((e,q,c)=(10,1,0)\). Let each regime persist for four operations and remove four integrity units between epochs. A joint parity observation before each epoch and a matching material revision when needed preserve the system through every regime sequence. With independent fair regimes, a fixed \(c=0\) system, or one restricted to a single uninformative diagnostic bit at each transition, survives \(N\) epochs with probability at most \(2^{-N}\).
For the probability bound, redraw the uniform mask independently of regime and past at each epoch. Choose the observed channel before either current value is seen and allow no other informative predecision cue.
\end{prop}
\begin{proof}\label{loc:core-family-835}
Revision costs at most \(3\), leaving at least \(7\) reserve units.
Two matched operations restore the reserve to its cap of \(10\). Four matched
operations raise integrity from \(1\) to \(5\), and the external
insult returns it to \(1\). Induction proves the first claim.
A system with fixed \(c=0\) fails on the first regime-1 epoch. For a one-bit
controller, conditional on the entire surviving past and the
previously selected channel's current bit, the fresh regime remains fair.
A wrong first operation removes the sole integrity unit. Hence
the conditional chance of surviving the epoch is at most \(1/2\).
Multiplying these conditional bounds gives the upper bound \(2^{-N}\), even when the controller's
guesses are correlated across epochs.
\end{proof}

\begin{lem}[The role of the self-index]\label{loc:core-family-839}
\label{lem:index}
Suppose \(n\) continuing systems occupy all \(n\) distinct regimes, with a uniformly random permutation assigning regimes to physical lineages. A model given only the unordered multiset of regimes cannot select the safe action for a designated focal lineage with probability above \(1/n\). If the observation identifies which regime is assigned to the focal lineage, a model using that link can select its safe action with probability \(1\).
\end{lem}
\begin{proof}\label{loc:core-family-843}
Conditioned on the unordered multiset, the focal lineage is equally likely to occupy each regime by permutation symmetry. Every fixed action succeeds for $(n-1)!$ of the $n!$ assignments. An indexed, regime-identifying observation resolves the assignment.
\end{proof}

Lemma~\ref{lem:index} distinguishes a forecast for the population from a forecast for \emph{this} continuing process. Identifying the focal lineage does not establish first-person awareness.

\section{Revision with three configurations}\label{ext:12012}

The second system has three possible material configurations and three environmental regimes, \(c,z\in\{0,1,2\}\). The system can revise along all directed pairs, but adjacent changes cost \(2\) units of reserve and the shortcut \(0\leftrightarrow2\) costs \(6\). Reserve is capped at \(12\), integrity at \(6\). A match adds net \((2,1)\), up to the caps. A mismatch subtracts \((1,1)\). Every revision spends its cost \emph{before} the operation. Failure at zero reserve or integrity is absorbing.

When the regime changes from \(0\) to \(2\), there are two simple routes from the installed configuration \(0\): direct \(0\to2\) and indirect \(0\to1\to2\). The indirect route requires less work for revision but exposes the system to an additional period of damage with configuration \(1\). For \(d\) compulsory mismatched periods before revision begins, Theorem~\ref{thm:path} gives
\begin{align}
 \text{direct route:}\quad &e_0\geq d+7,\quad q_0\geq d+1, \label{eq:direct}\\
 \text{indirect route:}\quad &e_0\geq d+6,\quad q_0\geq d+2. \label{eq:indirect}
\end{align}
With no compulsory delay, \((e_0,q_0)=(6,2)\) is viable only by the indirect route, whereas \((7,1)\) is viable only by the direct route. Neither route dominates the other: the viable choice depends on the system's \emph{joint} energetic and structural condition.

\begin{prop}[Exact three-configuration transition frontier]\label{loc:core-family-860}
\label{prop:count3}
Among the \(12\cdot6=72\) positive initial reserve--integrity states at \(c=0\), the numbers surviving a permanent change to \(z=2\) with revision delays \(d=0,\ldots,5\) are
\[
 41,\quad29,\quad19,\quad11,\quad5,\quad1.
\]
The fixed-\(c=0\) system has no indefinitely viable state in regime \(2\).
\end{prop}
\begin{proof}\label{loc:core-family-868}
For each \(d\), take the union of integer pairs satisfying \eqref{eq:direct} or \eqref{eq:indirect} within \(1\leq e_0\leq12\), \(1\leq q_0\leq6\). The direct route contributes \((6-d)(6-d)\) states for \(0\leq d\leq5\). The indirect route adds precisely the states at \(e_0=d+6\), \(q_0\in\{d+2,\ldots,6\}\), giving \((5-d)\) additional states for \(0\leq d\leq4\) and zero at \(d=5\). Thus the total is \((6-d)^2+\max(5-d,0)\). With the old configuration fixed, integrity decreases by one each period.
\end{proof}

For the information component, take \(n=3\) in Theorem~\ref{thm:joint}: \(X\) is a uniform trit and \(Y=Z-X\bmod3\). Begin at \((e,q,c)=(7,1,0)\). Holding is safe for \(Z=0\); revising directly to \(1\) costs \(2\) and is safe for \(Z=1\); revising directly to \(2\) costs \(6\) and is safe for \(Z=2\). Any wrong first choice is lethal because the integrity reserve is \(1\). The joint model chooses among its own action-conditioned continuations with probability \(1\) of survival. Enumerating all \(3^3=27\) deterministic policies based on a single trit for each of the two channels gives the exact maximum \(1/3\).

\begin{prop}[Repeated ternary transitions]\label{loc:core-family-874}
\label{prop:recurrent}
Start the three-configuration system at \((e,q,c)=(12,1,0)\). Each environmental epoch lasts four operations, each of which can be matched or mismatched, and a prescribed insult removes four integrity units between epochs. A joint observation identifies the new regime before the first operation of each epoch. For every regime sequence, choosing the matching constraint before the first operation preserves the lineage for arbitrarily many epochs. If regimes are independent uniform trits, a fixed \(c=0\) controller survives \(N\) epochs with probability \(3^{-N}\). A controller restricted to either uninformative trit at each new epoch cannot do better.
The probability comparison uses a fresh uniform mask independent of the regime and history at each epoch. Select one channel before observing the current pair, with no other informative predecision cue.
\end{prop}
\begin{proof}\label{loc:core-family-879}
For every pair of configurations, direct revision costs at most \(6\), so a reserve of \(12\) at the start of the epoch remains positive after revision. Four matched operations restore reserve to its cap \(12\) and raise integrity from \(1\) to \(5\). The inter-epoch insult returns integrity to \(1\). This proves the claimed invariant start state by induction. A fixed \(c=0\) system fails on the first nonzero regime because the first mismatched operation removes its sole integrity unit. Conditional on each surviving past, the selected channel leaves the regime uniform. By Theorem~\ref{thm:joint} the conditional chance of the unique safe action is at most $1/3$. The chain rule gives the result. A reused mask could be inferred from the last successful action and the corresponding observed trit, so a one-epoch marginal test would not suffice.
\end{proof}

\section{Funding the ongoing model}\label{ext:12045}
\label{sec:model-cost}

The model in \eqref{eq:selfmodel} must itself be a physical process. Suppose that a decision and the accompanying model update together consume \(\mu\) units of reserve \emph{before} any revision and operation in each period. In the network example, a matching operation delivers \(g=2\) units after the system has paid the model debit and ordinary running and repair costs. The gain \(g\) excludes the model debit. Hence a continuously matched system changes its reserve by \(g-\mu\) per period until a cap is reached. The model debit therefore affects the reserve required at every step.

\begin{thm}[Funded revision-path criterion]\label{loc:core-family-888}
\label{thm:funded-path}
Under the assumptions of Theorem~\ref{thm:path}, additionally charge a constant \(\mu\geq0\) before every operation, and let a matching operation return a gross increment \(g\ge0\) after that charge, for a net gain \(g-\mu\) before clipping. If \(g\geq\mu\), an initial state survives indefinitely after \(d\) compulsory mismatches if and only if a simple route \(\pi=(c_0,\ldots,c_k=z)\) satisfies
\begin{align}
 e_0&>\sum_{j=1}^k\rho(c_{j-1},c_j)
       +(d+k-1)\delta_e+(d+k)\mu,\label{eq:funded-energy}\\
 q_0&>(d+k-1)\delta_q.\label{eq:funded-integrity}
\end{align}
If \(g<\mu\) and there is no other work source in the stipulated regime, no finite-reserve state can survive indefinitely, even after reaching the matching configuration.
\end{thm}
\begin{proof}\label{loc:core-family-898}
There are \(d+k\) model updates through the first matching operation: one per compulsory hold and one per traversed edge. There are \(d+k-1\) mismatched operations. All these debits precede the first matching gain. Positivity immediately before that gain gives \eqref{eq:funded-energy}--\eqref{eq:funded-integrity}. Every earlier prefix has smaller nonnegative debits. If \(g\geq\mu\), the first matching gain leaves more than \(\mu\) in reserve even after clipping. Indeed, both the positive pre-gain balance plus \(g\) and the reserve cap, which is at least \(e_0\), exceed \(\mu\). Subsequent matching holds therefore remain affordable and decrease neither reserve nor integrity. Necessity follows by the same removal of holds and cycles as in Theorem~\ref{thm:path}. If \(0\le g<\mu\), every matching period removes at least \(\mu-g>0\) reserve, and a mismatch removes at least \(\mu\), so a finite reserve eventually fails.
\end{proof}

For the three-configuration network, \(\delta_e=\delta_q=1\), \(g=2\), and the direct route \(0\to2\) costs \(6\) while the indirect route \(0\to1\to2\) costs \(4\). With integer reserve and integrity and delay $d=0$, the direct guard is $e_0\ge\lfloor6+\mu\rfloor+1$, $q_0\ge1$. The indirect guard is $e_0\ge\lfloor5+2\mu\rfloor+1$, $q_0\ge2$. The extra update removes the advantage of the indirect route at $\mu=1$.

\begin{prop}[Transition-rate boundary with model cost]\label{loc:core-family-904}
\label{prop:funded-recurrent}
Keep the network caps \(e_{\max}=12,q_{\max}=6\), maximum direct revision cost \(\rho_{\max}=6\), matched yield before model costs \(g=2\), and a four-unit integrity insult between epochs. Begin at \((e,q)=(12,1)\). Let each epoch contain \(H\geq4\) operations after the joint signal. For \(\mu\in\{0,1,2\}\), the policy that immediately installs the matching configuration survives every infinite sequence of regimes if and only if
\begin{equation}
 H(2-\mu)\geq6.
 \label{eq:rate}
\end{equation}
\end{prop}
\begin{proof}\label{loc:core-family-912}
At full reserve, paying for the model and any direct revision is safe because \(12>\mu+6\). If \eqref{eq:rate} holds, the \(H\) matched periods restore at least the maximum revision work before the next epoch, so the reserve returns to \(12\). Four or more matched repair operations raise integrity from at least \(1\) to at least \(5\). The following four-unit insult leaves it positive. This establishes a controlled invariant set by induction. Conversely, if \eqref{eq:rate} fails, alternate regimes \(0,2,0,2,\ldots\). Every transition costs \(6\), while each epoch repays only \(H(2-\mu)<6\). After finitely many switches the finite reserve cannot pay the next model-and-revision cost, so no policy of immediate correct revision survives every infinite regime sequence.
\end{proof}

For \(\mu>g\), Theorem~\ref{thm:funded-path} gives zero viable states in Table~\ref{tab:model-cost}. For \(\mu\leq g\), count the union of the two integer upper rectangles defined by \eqref{eq:funded-energy} and \eqref{eq:funded-integrity}. For each integrity level, use the smaller admissible reserve threshold and count the stock values through twelve. If no route is available, the contribution is zero.

\begin{table}[H]
\centering
\caption{Viable initial states out of \(72\) after a permanent \(0\to2\) change, with model work cost \(\mu\) paid before each operation.}
\label{tab:model-cost}
\begin{tabular}{lrrrrrr}
\toprule
Delay \(d\) & 0 & 1 & 2 & 3 & 4 & 5\\
\midrule
\(\mu=0\) & 41 & 29 & 19 & 11 & 5 & 1\\
\(\mu=1\) & 30 & 15 & 4 & 0 & 0 & 0\\
\(\mu=2\) & 24 & 5 & 0 & 0 & 0 & 0\\
\(\mu=3\) & 0 & 0 & 0 & 0 & 0 & 0\\
\bottomrule
\end{tabular}
\end{table}

\subsection{A conserved-token realisation of the maintenance loop}\label{ext:12096}
\label{sec:token}

We can implement the network update with an automaton that records every material transfer. Let \(q\) count active repair sites and \(b=6-q\) damaged sites in the same persisting machinery. Let \(w\) count the work-equivalent energy exported to waste and \(f\) the number of compatible four-unit environmental fuel packets accepted so far. The physical routing register is \(c\). Its revision requires an active site and draws work from the same reserve \(e\) that sustains operation and the model. The augmented state is \(\widehat s=(e,q,b,c,w,f)\). A compatible packet can be transduced only while \(q>0\), and one active site can use it to repair one damaged site.

Paying model work \(\mu\) and revision work \(\rho(c,c')\) before an operation replaces \((e,c,w)\) with \((e-\mu-\rho,c',w+\mu+\rho)\), provided the remaining reserve stays positive. For a compatible operation after those payments, let \(a=\min\{2,12-e\}\) and \(r=\min\{1,b\}\). The token updates are
\begin{align}
 (e,q,b,w,f)&\longmapsto(e+a,q+r,b-r,w+4-a-r,f+1) &&(c=z),\label{eq:token-match}\\
 (e,q,b,w,f)&\longmapsto(e-1,q-1,b+1,w+2,f) &&(c\ne z).\label{eq:token-mismatch}
\end{align}
The first rule stores at most two work units, repairs at most one site, and sends at least one unit to waste. At a cap, any unused allocation goes to waste. The second rule consumes one stored work unit and disables one active site, with both work equivalents exported. An external insult disabling \(j\leq q\) sites replaces \((q,b,w)\) by \((q-j,b+j,w+j)\). The routing register has unchanged material identity across a revision. Failed machinery with \(e\leq0\) or \(q\leq0\) cannot revise or transduce further packets.

\begin{prop}[Conserved-token lift of funded continuity]\label{loc:core-family-946}
\label{prop:token-lift}
For every admitted transition of this automaton, the site count and work-equivalent ledger obey
\begin{equation}
 q+b=6,\qquad e+q+w-4f=e_0+q_0+w_0-4f_0.
 \label{eq:token-invariant}
\end{equation}
Every viable trajectory of the funded three-configuration witness has an exact lift to this automaton, and the projection of every viable lifted trajectory onto \((e,q,c)\) obeys the witness dynamics. Its transition frontiers and the boundary \eqref{eq:rate} therefore remain unchanged under this explicit accounting.
\end{prop}
\begin{proof}\label{loc:core-family-955}
Payments for the model and revision transfer the corresponding amounts from \(e\) to \(w\). In \eqref{eq:token-match}, the changes in \(e,q,w,f\) are \((a,r,4-a-r,1)\), whose contribution to the second invariant is \(a+r+(4-a-r)-4=0\). Repair exchanges one damaged site for one active site. In \eqref{eq:token-mismatch}, the changes are \((-1,-1,+2,0)\), again contributing zero, and one active site becomes damaged. An insult converts \(j\) active sites to damaged sites and adds \(j\) waste units. These checks prove both invariants by induction. Dropping \((b,w,f)\) from the compatible and mismatched rules gives exactly the funded witness updates, including its caps and the debit order. An unaffordable proposed revision is inadmissible and cannot occur on a viable trajectory in either representation. Starting with \(b_0=6-q_0\) and arbitrary consistent \((w_0,f_0)\) constructs the lift at every step. Each update fixes the next counters uniquely, so lifts of successive finite prefixes agree on their overlap and give a lift of an infinite viable path.
\end{proof}

In this abstract \emph{open material realisation}, an active part of the organisation enables its own repair. Its operation harvests the work needed to revise its routing and maintain its model. The construction alone determines neither a chemical reaction mechanism nor a microscopic entropy production rate. It makes no inference about subjective experience.
\par\endgroup

\section{What can be established from a restricted record?}\label{core:observed}
A repair can change the law governing subsequent operation even when the observer sees only a light indicating continued service. We first keep track of the hidden resources. We then ask when the information extracted from this record is worth its own cost.

\subsection{Optimal continuation and first entry}\label{core:hidden}
Consider a finite set of active states $S$, a finite nonempty action set $A$ and a finite report alphabet $O$. The joint matrix $K_{ao}(i,j)$ gives the probability of reporting $o$ and reaching active state $j$ after action $a$ at $i$. For fixed $i,a$ its sum over $o,j$ is at most one. The missing mass is observed termination. Each action has a row recording its actual outcome even where a physical constraint prevents execution. The controller sees only its past actions and reports and may use independent private randomness. Include in $i$ all variables on which future transitions and tested events depend, including the lineage and any trial still in progress. Certifying an interval requires a monitor that records the relevant history throughout it. If the augmented process is not known to be strong Markov at a proposed stop, retain the conditional law on the whole stopped history in each composition.

Starting with belief row $b$, put $m_{ao}(b)=bK_{ao}\one$ and $\phi_{ao}(b)=bK_{ao}/m_{ao}(b)$ on positive mass. Give a zero-mass posterior any fixed value. The finite-horizon recursion \eqref{eq:bellman} becomes
\[
 V_0=1,\qquad V_{n+1}(b)=
 \max_{a\in A}\sum_o m_{ao}(b)V_n(\phi_{ao}(b)).
\]
To see that no memory of earlier actions can improve on this value, multiply the matrices on the observed word $h$ with its successive policy probabilities. For conditional action probabilities $\pi_h(a)$, the product row
\[
 q_\varnothing=b,\qquad q_{h(a,o)}=\pi_h(a)q_hK_{ao}
\]
gives the joint mass of the word and the hidden active state. The policy factors cancel on normalising. An independent private random tape gives the same factorisation by integrating over exactly the tapes compatible with that word. Conditioning on the first action and observation proves the recursion by induction. A randomised action gives a convex combination and a maximiser is available at each stage \citep{adaptSmallwood}.

These values decrease to a Borel function $V$ since each finite expression is Borel. The finite sums and maximum preserve decreasing limits, so $V$ is a fixed point. It is the greatest fixed point with values in $[0,1]$ by iteration from one. Select the first maximising action in a fixed order at each belief, a measurable rule. The fixed point identity gives
\[
 \E[\one_{\{\text{active at }n\}}V(b_n)]=V(b)
\]
by induction. Hence every finite survival probability is at least $V(b)$ for this rule. Continuity from above and the upper bound $V_n(b)$ for every policy give equality in the infinite experiment. A real device must still implement the belief rule with its actual memory and budget. For example, take an unobserved fair bit, resampled after each successful guess. A mismatch terminates the trajectory. The surviving posterior is always uniform, giving $2^{-n}$ for every uninformed policy, while direct access to the bit permits survival with certainty.

For entry into a target before failure, use the same matrices restricted to surviving precursors and write $J_a(i)$ for the immediate successful exit probability. Start in the precursor set and use those restricted matrices in $q_h$, so only unresolved histories contribute. For a history rule $\pi_h$ the mass of first success at $n+1$ is
\[
 f_{n+1}=\sum_{h\in(A\times O)^n}\sum_a \pi_h(a)q_h J_a.
\]
At each step the old active mass splits into surviving precursor, successful exit and failed exit. Thus the cumulative target probability through $N$ is $\sum_{j=1}^N f_j$ and its limit $p$ is the probability of eventual target-first entry. If $p>0$, monotone summation gives conditional mean entry time $\sum_{j\ge1}jf_j/p$, possibly infinite. If every unresolved history at multiples of $m\ge1$ has conditional mass at least $\beta>0$ of target-first entry in the next $m$ steps, the unresolved mass after $k$ blocks is at most $(1-\beta)^k$. Summing this tail bounds mean time to resolution by $m/\beta$, and the first block alone gives $p\ge\beta$.

\subsection{The cost of indistinguishable histories}\label{core:colors}
Take finitely many histories $h$ and queries $q$, with joint weights $w_{hq}$ summing to one on the declared tests. Specify the common query domain before comparing encoders. When a pair is inadmissible, omit its constraint and assign it zero weight in the sums. The pointwise comparison includes admissible pairs even at zero weight. A deterministic register records a colour $c(h)$ before the query. Only this colour and the query are available to the decoder. Binary action $a$ succeeds with probability $s_{hqa}$. Join two histories by an edge if a common query requires opposite strict maximisers. Exact pointwise optimality requires a proper colouring. Conversely, within a colour, any strict preferences on the same query have the same sign. Taking that action, or either on a complete tie, is optimal. Thus the chromatic number is exact with an unrestricted encoder. With a common domain for all histories and the complete family of calibrated lotteries it equals the number of predictive classes, since a rational lottery between distinct probabilities separates them. For a test to time $n$ one must specify the actions through time $n$ or supply the law of the remaining actions. The extension to approximate comparisons was proved in Theorem~\ref{thm:hybrid-packing}.

Choose a witnessing query on each edge. Let $\beta_G$ be the minimum over the two ends of all these edges of $w_{hq}|s_{hq1}-s_{hq0}|$. Suppose there is at least one edge. If the register has fewer states than the chromatic number, the endpoints of some edge must share a state. Order the endpoints so the first prefers action one. If the shared decision selects action one with probability $z$, the two weighted regrets sum to at least $\beta_G[(1-z)+z]$. The resulting upper bound is $S_*-\beta_G$, where $S_*=\sum_{h,q}w_{hq}\max_a s_{hqa}$. A zero weight can make the estimate vacuous. With a fixed finite number of register states, the maximum success probability before costs is
\[
 \max_c \sum_{m,q}\max_a \sum_{h:c(h)=m}w_{hq}s_{hqa}.
\]
Indeed, each decoder cell is optimised separately. Randomised encoding or decoding gives no larger maximum because, with the other rule fixed, each random choice is linear in its probabilities and admits a deterministic maximiser. Independent shared randomisation only averages pairs of rules.

If the estimates are uniformly accurate to $\varepsilon$ and the rule actually maximises them, the regret on each query is at most $2\varepsilon$ by inserting both estimates between the best true value and the chosen true value. This step requires the maximising decision. Accurate estimates alone permit choosing the worst action. If the full cost of reaching a test, including any null report or interruption, making the measurement and acting on it reduces unconditional survival by at most $\kappa$, the lower bound on survival after costs is $S_*-2\varepsilon-\kappa$. For two equally probable histories with success pairs $(.9,.6)$ and $(.6,.9)$ at one query, $\beta_G=.15$ and the best one-state score is $.75$. A correctly used record costing $.08$ in survival probability achieves $.82$. Any cheaper circuit with access to the same distinguishing observation can also use it.

If a trial produces this architecture, resets, or fails with probabilities $p,r,f$ summing to one, $p>0$, its initial fraction among live endpoints is $w=p/(p+r)$. Suppose the two surviving types have constant conditional survival probabilities $t>s$ per challenge and no further conversions. Their surviving masses are proportional to $wt^n$ and $(1-w)s^n$. For $w<1$, $s>0$ and $0<\delta<1$, division and taking logarithms show that the model fraction is at least $1-\delta$ exactly when
\[
 n\ge\max\!\left\{0,\left\lceil
 \frac{\log[(1-w)(1-\delta)/(w\delta)]}{\log(t/s)}
 \right\rceil\right\}.
\]
For $w=1$ no challenge is required. For $s=0$ at most one suffices. With independent complete resets, the probability of reaching a new assembly trial is $r^j$ for a trial preceded by $j$ resets. Summing gives eventual assembly probability $p/(p+f)$ and mean time $d/(p+f)$ for mean trial duration $d$. Trial duration may depend on the outcome.

\subsection{Paid restarts through a dormant interval}\label{core:restarters}
A lineage can persist between successive censuses even if every original parent dies. Let a parent start in state $i$ of a finite killed continuous-time Markov chain with live generator $Q$. During $[0,L]$, with $0<L<\infty$, state $j$ produces funded offspring one at a time at rate $\beta_j$. Conditional on a completion at time $t$, let $\sigma_j(t)$ be the chance that the daughter is in the specified state at the next census, including the effects of any damage before that census. Use a measurable qualification law conditional on time, pre-emission state and channel, valid also given the earlier history. Average over actual destinations with their relative emission rates, setting $\sigma_j(t)=0$ when $\beta_j=0$. Keep emissions that leave the parent's recorded state unchanged. Let $N$ count qualified daughters reaching the census, excluding any surviving parent. Its expectation is
\[
 \E_i N=\int_0^L\sum_j (e^{Qt})_{ij}\beta_j\sigma_j(t)\,dt .
\]
To prove this, choose a proposal rate $a$ above all total event rates, including hidden emissions. At each tick, the transition matrix on live states is $I+Q/a$ after counting self-transitions. The density of tick $n+1$ is $ae^{-at}(at)^n/n!$. The conditional pre-tick row is the initial row times $(I+Q/a)^n$, and the expected count from that tick in state $j$ is $\beta_j\sigma_j(t)/a$. Summing nonnegative terms gives the exponential series, bounded in total by $aL$.

Assume that at each census every qualified individual starts afresh from the same state $i$, with the same offspring law, independent clocks and supplies and no interference. Write $p_n$ for survival to generation $n$. Then $p_0=1$ and $p_{n+1}=\E[1-(1-p_n)^N]$. Dividing the right side at $x=p_n>0$ by $x$ gives $R(x)=\E\sum_{j<N}(1-x)^j$, which extends continuously to zero by dominated convergence with dominating variable $N$. If $\E N>1$, small positive $x$ satisfies $xR(x)>x$ and provides a lower bound for all iterates by monotonicity of the survival map. If $\E N\le1$, $R(x)<1$ for $x>0$ except for $N=1$ almost surely. There is a positive probability of no proposal in a finite window, which excludes this exception. By continuity from above the decreasing survival events therefore have intersection of positive probability exactly when $\E N>1$. Each realised family tree is finitely branching. If descendants exist at arbitrary depths, a child with unbounded descendant depth can be chosen successively, yielding an infinite ancestral line.

Start in the charged state with $b,g>0$. With charged-to-depleted emission rate $b$, recharge $g$, loss $d>0$ and constant qualification $s$, the charged probability at $t$ is $e^{-dt}(g+b e^{-(b+g)t})/(b+g)$ by the two-state equation. Put $F(u)=(1-e^{-uL})/u$. The mean is $sb[gF(d)+bF(b+g+d)]/(b+g)$, tending to $sb(g+d)/[d(b+g+d)]$ as $L\to\infty$. At $L=d=1$ and $s=(4/5)e^{-1/10}$ it exceeds two for $b=g=10$ and lies below one for $b=g=1$. The physical support of the routes is the same in these two cases.

\subsection{Repeated execution and the zero-rate boundary}\label{core:zero-rate}
For a finite homogeneous jump system, retain marks on every transaction, even if its projected state stays fixed. Include a trap as a closed singleton. From each transient state, a path of positive probability leads to a closed class in at most as many steps as there are states in the embedded chain. The minimum of the finitely many selected path probabilities is positive, so the probability of avoiding all closed classes for $k$ such blocks decays geometrically. Within an irreducible closed class the identical argument, appending any specified positive edge, gives infinitely many occurrences of that edge almost surely. A nonexplosive clock and positive event rates on the required transitions transfer the assertion to physical time. Sum the first-entry masses of the disjoint safe classes with the specified recurrent marks to obtain the probability of perpetual marked recurrence. Given this event with positive probability, eventual membership in a class carrying the specified predictive mechanism has probability one precisely when no qualifying class without it is accessible.

Consider a supported host that updates a record from a sensed binary state, writes two action-conditioned predictions, reads the preferred route and executes the choice. At the second stage, let each action have a point prediction of its specified consequence conditional on the bit. Exchanging the two predicted outcomes exchanges the choice. Each of the four stages consumes one work unit. On the fourth stage the debit and a receipt of four units occur in a single transaction. Assume the host maintains and funds its idle state throughout arbitrary waits. Starting at four, the stock after $n$ stages is $4-(n\bmod 4)$, so every prefix is funded. Drive the stages with a Poisson clock of rate $r=R\varepsilon$ for fixed $R>0$ and let \(N_t\) count its ticks by time \(t\). At zero rate no cycle can occur. For $r>0$ and any $j$,
\[
 2^{-j}\Pr(N_t\le j)\le\E 2^{-N_t}=e^{-rt/2}.
\]
Letting $t$ increase and intersecting over integer $j$ gives infinitely many completed cycles almost surely.

Compare the two rates using histories that coincide in the absence of proposals and adaptive tests that cannot read the parameter or unused clock directly. At horizon $k$ the records differ only if some proposal occurs. Total variation is at most $1-e^{-rk}$, and the difference in mean normalised accounts, each account having norm at most $B$ on every path, is bounded by $2B(1-e^{-rk})$. Summing with weights $2^{-k}$ gives distance at most $2(1+2B)R\varepsilon$. Thus a continuous binary assignment cannot separate zero from all positive rates. For independent observations with total exposure $L$, the common no-proposal event has probability $e^{-rL}$. Any equal-prior decision therefore has error at least $e^{-rL}/2$.

\paragraph{A conditional observation model.}
One may add an independent premise assigning a mark to each candidate operation. Conditional on the entire physical path, let these marks be independent draws from a kernel $K(s_j,\cdot)$ on episode types including a null symbol, with predeclared physical signatures $s_j$. Assume episodes begin exactly at candidate completions with non-null marks. Write $p(s)$ for the probability of a non-null mark. A total variation bound $L_K d(s,s_a)$ relative to an anchor with probability $p_a$ gives $p(s)\ge p_-=\max(0,p_a-L_Kr)$ within radius $r$. For all candidate completions $C_T$ through time $T$, almost surely finite, and the calibrated subset $J_T$,
\[
 \Pr(\text{no episode by }T\mid\text{path})=
 \prod_{j\in C_T}(1-p(s_j))
 \le\prod_{j\in J_T}(1-p(s_j))\le(1-p_-)^{|J_T|}.
\]
Equality in the first bound holds exactly when some retained factor is zero or every omitted factor is one. Infinitely many calibrated completions with $p_->0$ thus imply eventual onset under this premise. A Poisson number of completions with mean $u$ and common probability $p$ gives mean count $up$ and no-onset probability $e^{-up}$ by summing the exponential series. A four-stage clock counts individual stages. Its probability of no first completion by scaled time $u$ is $W(u)=e^{-u}(1+u+u^2/2+u^3/6)$. Expansion gives $W(u)^2-W(2u)=e^{-2u}(7u^4/12+u^5/6+u^6/36)>0$ for $u>0$, excluding the exponential law. The physical clock supplies no evidence for the additional mark kernel.

\section{Alternative tests of handoff, persistence and material origin}
\label{phys:variants}

The following comparisons isolate differences that can survive matching the current function, the amount of work available and even the entire observed history. Each conclusion refers to stated measurements on a fixed physical boundary.

\subsection{When a trial precedes the irreversible choice}
\label{phys:trial}
A candidate may be physically present while the incumbent still supplies the indispensable operation. Test this by matched removals. During the trial, removing the candidate must leave an incumbent continuation and removing the incumbent must destroy that continuation. After promotion the roles reverse. Check the actual costs and consequences of trial failure as well. If the readout never affects promotion, its predictive accuracy alone cannot account for selection. Retention of a lossless testing mechanism suffices on return. A consumed mechanism needs restoration, as in Proposition~\ref{prop:v6-wording-gap}.

Let $E$ be a fair bit and suppose exactly one of two commitments works in each regime, with opposite correct commitments. Conditional on all the information available before an irrevocable action $A$, including any passive selection, suppose $E$ remains fair. Then $\Pr(A=E)=1/2$ by conditioning, also for randomised $A$. In particular, if every informative probe first commits the only continuing route and a mistaken commitment kills it before correction, no later observation can improve this bound. A reversible probe or a backup changes that premise.

A paid trial of length $\tau$ that finishes in time yields one possible improvement. Write $S(\tau)$ for survival through delivery, $1-\epsilon$ for correct selection given delivery, and $q$ for successful handoff and renewed readiness given both. With failed preparation included in the applicable factor, the chain rule gives the following condition for a strict improvement
\[
 S(\tau)(1-\epsilon)q>S(0)q_0/2
\]
over blind commitment. Here $S(0)$ is the chance of reaching the blind decision with the bit still fair and $q_0$ is the chance of qualification conditional on reaching it and choosing correctly. A branch of zero probability contributes zero regardless of its subsequent factors. Marginal independence from the regime and error is insufficient. If survival and potential qualification are both determined by the same independent fair coin toss, their joint probability is $1/2$ while their marginal product is $1/4$. For a material route and a learned predictor indexed by $i$, any route meeting its installation and renewal budget with delay $\tau_i$, constant baseline hazard $h$, additional loss $\delta_i$, error $\epsilon_i$ and qualification $q_i$ analogously scores
$e^{-h\tau_i}(1-\delta_i)(1-\epsilon_i)q_i$
with successive conditional probabilities. For this objective, the product ranks the feasible routes. The information value at matched post-trial states in Section~\ref{d:sec:seat} concerns a different decision.

If the first eligible pair arrives at Poisson rate $\lambda$ independently of the incumbent hazard $h$, let $D$ be the deadline. For $D>\tau$ and $\lambda+h>0$ the success probability is
\begin{equation}\label{phys:pairwindow}
 q(1-\epsilon)e^{-h\tau}\int_0^{D-\tau}\lambda e^{-(\lambda+h)t}\,\dd t
 =q(1-\epsilon)e^{-h\tau}\frac{\lambda}{\lambda+h}
                  (1-e^{-(\lambda+h)(D-\tau)}) .
\end{equation}
The integrand accounts for the time to the first arrival and survival until then. The factors outside the integral account for trial survival and correct, qualified delivery conditional on arrival, uniformly over arrival times. When the waiting interval is empty or $\lambda=0$ the value is zero. For a fixed positive waiting interval, increasing $\lambda$ gives limiting value $q(1-\epsilon)e^{-h\tau}$.

For any physically acquired history $H$, including inherited information, a model $M$ computed by a common kernel from $H$ satisfies $I(E;M)\le I(E;H)$ if its additional draws are independent of $E$ conditional on $H$. Indeed, by the chain rule,
$I(E;H,M)=I(E;H)+I(E;M\mid H)=I(E;M)+I(E;H\mid M)$,
and the first conditional term vanishes. This includes repeated internal simulations. Independence of a fresh challenge from $H$ therefore precludes a predictive advantage over the prior from $M$ alone. The transfer claim across substrates requires evidence that changing trial accuracy changes subsequent paid performance at matched supply, present viability and competing selection. A distinction between thresholds in a specified formation ensemble supplies no uniform probability bound for untested ensembles. A further identification of integrated prospective control with experience is an independent hypothesis under Theorem~\ref{thm:bridge-independence}.

\subsection{A hidden change of mode and a first-hit calculation}
\label{phys:modehit}
Start two units in mode zero and couple them with the same Poisson replacement times of rate $r$ and the same independent loss time of rate $d$. In the first unit, every replacement preserves mode zero. In the second, each replacement in mode zero installs mode one with probability $p$, independently, and subsequent replacements preserve mode one. Both modes have identical present function. Every record of unmarked replacements, present service and loss therefore agrees, path by path. If only mode one can maintain and renew the future function at $T$, the conditional chances given survival are zero and $1-e^{-rpT}$, respectively. Indeed, the probability of no marked replacement is the Poisson generating function evaluated at $1-p$. Unconditional probabilities carry the additional factor $e^{-dT}$. No assessment before installation is needed for this separation.

More generally, let a finite generator $Q$ have pre-entry states $N$, targets $A$ and additional loss rate matrix $D$ diagonal on $N$. Put $L=Q_{NN}-D$. At a first hit of $a\in A$ with remaining time $s$, let $q_a(s)$ be the chance of meeting the actual remaining qualification test. Include any history needed for this law in the entry state. The vector of qualified entry probabilities is
\begin{equation}\label{phys:qualify}
 h(T)=\int_0^T e^{Lt}Q_{NA}q(T-t)\,\dd t.
\end{equation}
The killed law through $t$ is $e^{Lt}$ by the finite forward equation, the matrix of entry rates is $Q_{NA}$, and the final factor conditions at entry. For constant $q$ and invertible $L$, differentiation of the exponential gives $(-L)^{-1}(I-e^{LT})Q_{NA}q$. Formula~\eqref{phys:qualify} remains valid without an inverse. At one state with attempt rate $\lambda$, loss rate $d$ and immediate success probability $q$, a single terminal attempt has value $q\lambda F_T(\lambda+d)$, where $F_T(a)=\int_0^T e^{-at}\,\dd t$. If each failed attempt leaves all resources and hazards unchanged and new attempts are independent, thinning instead gives $\lambda qF_T(\lambda q+d)$. Neither formula treats an unfinished qualification at the deadline as a success.

\paragraph{Equal present performance with different accessible intermediates.}
Consider an abstract binary register with independent flip probability $\epsilon$ at each position on every attempted replacement. The probability of moving from $x$ to $y$ at one attempt is $\epsilon^{H(x,y)}(1-\epsilon)^{n-H(x,y)}$, where $H$ denotes Hamming distance. Use independently specified sets of old and new eligible states. Entry to the latter ends the trial. A transition outside both sets loses the sole operative register. Any further qualifying test can reduce the entry score.

For example, assign a weighted count $S_z$ of agreements with a regime-dependent reference. The illustrative saturating output $v_*c/(K_*e^{-\gamma S_z}+c)$ reaches $v_{\min}\in(0,v_*)$ exactly when
$S_z\ge\gamma^{-1}\log(v_{\min} K_*/[c(v_*-v_{\min})])$
by multiplication by the positive denominator, with all scale factors positive. Set the threshold to $1.5$. With old reference $00$ and weights $(1,1)$ only $00$ is eligible. Weights $(1.6,.4)$ add $01$ without changing the present score of $00$. The new reference $11$ with unit weights admits only $11$. At rate one, $\epsilon=.1$, independent loss rate $.05$, $T=10$ and immediate qualification, the two killed matrices and target columns are
\[
 L_1=(-.24),\qquad b_1=(.01),\qquad
 L_2=\mat{-.24&.09\\.09&-.24},\qquad b_2=\mat{.01\\.09}.
\]
Indeed, replacement by an identical copy preserves the register with probability $.81$, and the allowed off-diagonal move changes exactly one bit. Decomposing $b_2$ along $(1,1)$ and $(1,-1)$ gives first-state scores
$.01 F_{10}(.24)$ and $.05 F_{10}(.15)-.04 F_{10}(.33)$,
which round to $.03788675$ and $.14221518$, respectively. One can verify the rounding by bounding $e^x$ with its degree-40 positive sum and adding at most $x^{41}/[41!(1-x/42)]$ for $0\le x\le3.3$, then taking reciprocals. With single-bit moves only, the first geometry has no viable passage and the second has the path $00,01,11$.

\subsection{A bound for a single operative register}
\label{phys:distance}
Take disjoint nonempty sets $V_0,V_1\subset\{0,1\}^n$ separated by minimum Hamming distance $m$. For balls of nonnegative integer radii $a,b$ about centres separated by $d>a+b$, this is $d-a-b$, by the triangle inequality and a shortest path between the centres. Start with a single register in $V_0$. Only an attempt from $V_0$ can give entry, and leaving both sets ends the trial. Require fresh independent flips of probability $\epsilon$ per coordinate on each attempt and a predictable attempt intensity at most $r$. A change to $V_1$ needs at least $m$ flips. Thus with independent destruction of rate $\delta>0$,
\begin{equation}\label{phys:register}
 \Pr(\text{qualified by }T)\le \lambda_* F_T(\lambda_*+\delta),\qquad
 \lambda_*=r\,\Pr\{\operatorname{Bin}(n,\epsilon)\ge m\}.
\end{equation}
Indeed, use rate-$r$ proposals and thin by the available conditional attempt probability. Give each proposal its own independent flip vector, even on a refusal. Proposals carrying at least $m$ flips form a Poisson process of rate $\lambda_*$ independent of destruction. Successful entry requires such a proposal first. For a general bounded conditional intensity, let $G(t)$ be the entry probability by $t$ before imposing independent destruction. Stop the attempt intensity on entry or termination. Integrating the expected entry intensity gives $G'(t)\le\lambda_*(1-G(t))$ almost everywhere, with $G$ absolutely continuous and $G(0)=0$. Hence $G(t)\le1-e^{-\lambda_*t}$. The probability of entry by $T$ before independent destruction is
\[
 e^{-\delta T}G(T)+\int_0^T\delta e^{-\delta t}G(t)\,\dd t
\]
by conditioning on the destruction time. Substitution gives \eqref{phys:register}. A work cost per attempt $w>0$ permits $r=\dot W/w$ only under an instantaneous intensity budget. Mean available power over a long period permits bursts.

For $u=m/n>\epsilon$, applying Markov's inequality to the exponential of the flip count gives the upper tail bound
$\inf_{t>0}[(1-\epsilon+\epsilon e^t)e^{-tu}]^n$.
At $0<\epsilon<u<1$ the minimum has $e^t=u(1-\epsilon)/[\epsilon(1-u)]$, giving $\exp[-n\KL(\operatorname{Ber}(u)\Vert\operatorname{Ber}(\epsilon))]$. The endpoints $u=1$ and $\epsilon=0$ follow by limits or direct counting. A retained spare or alternative support through the gap changes the premise of \eqref{phys:register}.

For two radius-one balls about opposite six-bit words the gap is four. Start at the old centre with $\epsilon=.1$, $r=1$, $\delta=.05$, $T=10$, and credit every first entry. Symmetry groups the surviving old words by distance zero or one from the centre. Put $e=\epsilon$, $g=1-e$. Direct counting gives
\[
 L=\mat{g^6-1.05&6eg^5\\eg^5&g^6+5e^2g^4-1.05},\qquad
 b=\mat{e^6+6e^5g\\e^5g+5e^4g^2+e^6}.
\]
For example, to stay at distance one either preserve the unique one or exchange its position with one of five zeros. To reach distance at least five from distance one, keep the one and flip all five zeros or all but one, or flip all six bits. Formula~\eqref{phys:qualify} gives $.0007114$ from the centre against the bound $.0099362$ in \eqref{phys:register}, rounded. To enclose this value, start $v_1=10b$ and set $v_{j+1}=10Lv_j/(j+1)$. The first component of $\sum_{j=1}^{89}v_j$ is the integrated series through that order. The remaining error is at most $\|v_{90}\|_\infty/(1-10\|L\|_\infty/91)$ with the maximum row-sum norm. Rational substitution gives an interval inside $(.00071135,.00071145)$. For the upper bound use $\lambda_*=15e^4g^2+6e^5g+e^6$ and the same scalar exponential enclosure as before to get $(.00993615,.00993625)$.

\subsection{Many interchangeable positions}
\label{phys:takeover}
Use a continuous-time version of neutral replacement \citep{physMoran}. Let each of $N\ge2$ positions initiate replacement at rate $r>0$ and choose a destination uniformly among all $N$. The donor copies its type exactly during this phase. When $k$ positions carry the new type, the rates of increase and decrease are both $a_k=rk(N-k)/N$. Consecutive downward jumps give a uniformly positive chance of absorption in at most $N$ changes, and mean holding times in interior states are bounded, so the absorption time $\tau$ has finite mean. Harmonicity and the endpoint values give fixation probability $h_k=k/N$. For $u_k=\E_k[\tau\one_{\{k_\tau=N\}}]$ the first hold contributes $h_k/(2a_k)$ since its length is independent of the direction. Thus
\[
 u_{k+1}-2u_k+u_{k-1}=-\frac{h_k}{a_k}=-\frac1{r(N-k)},\qquad u_0=u_N=0 .
\]
Sum the first differences $d_j=u_j-u_{j-1}$, using $d_j=d_1-\sum_{k<j}1/[r(N-k)]$. Then $0=Nd_1-(N-1)/r$ and the conditional mean fixation time from one copy of the new type is $u_1/h_1=(N-1)/r$. For rare new copies appearing independently with probability $\mu$ per replacement, neglecting overlap gives the substitution-rate approximation $Nr\mu/N=r\mu$. The completion time still depends on $N$.

If the new type has initiator rate $r(1+s)$ with $s>0$, subtracting the two jump drifts and dividing by $N$ gives $rsx(1-x)$ at fraction $x$. In a deterministic approximation, integration of $\dd x/[x(1-x)]$ from $1/N$ to $1-1/N$ gives duration $2\log(N-1)/(rs)$. This endpoint is short of fixation. Net growth requires at least $N-2$ replacements, costing at least $w(N-2)$ at price $w$. A power cap $P$ then bounds the time below by $w(N-2)/P$ if no work is available in advance or in bursts. The biased drift supplies neither a stochastic fixation time from one copy nor a guarantee that the continuing unit benefits from the change.

\subsection{Activity after the last possible revision}
\label{phys:lesion}
Keep the same incumbent and material boundary for every registered test requiring a genuine revision. In the lesion model of Proposition~\ref{prop:hl-terminal-active}, a permanent lesion at $S$ eliminates all future revision routes, while ordinary repair continues until independent failure after an exponential time of rate $f>0$. Every component of the revision profile is zero both during this remaining active interval and after failure. Even the whole profile history through $t$ together with the extra information $S=s<t$ leaves posterior probability $p(s)=e^{-f(t-s)}$ of current activity. Indeed, the post-lesion profile is constant and the delay from lesion to failure is independent of pre-lesion history. Conditional on $s$, no randomised classifier can have error smaller than $\min\{p(s),1-p(s)\}$ since the error is affine in the probability of choosing the active label. With lesion rate $\ell>0$ the unconditional error is therefore at least
\[
 \int_0^t \ell e^{-\ell s}\min\{p(s),1-p(s)\}\,\dd s>0\qquad(t>0)
\]
even with the extra information. Omitting that information cannot improve the bound. Integration of $\ell e^{-\ell s}p(s)$ gives active post-lesion occupancy
$\ell(e^{-\ell t}-e^{-ft})/(f-\ell)$ for $f\ne\ell$ and $\ell t e^{-\ell t}$ otherwise. Identification of activity with living status would require a further premise.

A related discontinuity affects any verdict based on support. Add a single paid transition at rate $\eta$ allowing an otherwise unreachable operative return. On a fixed time interval of length $T$ couple until its first proposal. Total variation is at most $1-e^{-\eta T}$, yet a return path now exists for every $\eta>0$. For fixed target sets and fixed interventions such probability differences tend to zero. A target \emph{defined} by absence of a possible return can change at once. For example the initial disabled singleton is already in that target at zero rate and is outside it for any positive rate when the new edge goes directly to an absorbing active state. A common fixed target is a separate hypothesis in any continuity argument. If an independent status assignment is locally constant across this change while a revision verdict changes, the two assignments cannot agree at both rates. The small total variation bound alone implies no such stability premise.

For the scale-limited switch of Proposition~\ref{prop:v9-blind-switch}, observing no spontaneous trigger through $\tau_0$ with probability at least $1-\epsilon_c$ requires $\eta\le-\log(1-\epsilon_c)/\tau_0$ for an exponential clock. The alignment event must also change the measured process. With aligned rate $u$ against switch rate $\eta$, the probability of the event before either switch or deadline is $uF_{\tau_0}(u+\eta)$ by integrating its first-event density. A positive rate cannot dispense with that separate guard. A continuously leaking reserve between discrete changes gives a piecewise deterministic process. The finite-state generator tests apply to it only after an exact finite representation is justified.

\subsection{A protected state that recurs on the challenge graph}
\label{phys:dormant}
Proposition~\ref{prop:v6-life-fixed-point} permits an initial interval before an active return. To allow protected intervals to recur, we change the admissible states on the graph. At each regime $z$ take disjoint active states $A_z$ and protected dormant states $D_z$. The latter must retain the specified lineage and protective structure. Restart success does not enter the eligibility test. Preserve the active guards and distinguish the same incumbent from a descendant according to the predeclared boundary. Register source and target modes, diagnostic perturbations, preparation, switching and dwell schedules, the recovery time and which edges require an internal change of material constraint. Include elapsed phase in the state if later laws depend on it. Let $P_e(x,y)$ mean existence of a safe paid path of positive probability on edge $e$ with those specifications. Include each required change verified by an intervention on the generator and restore all consumed capacity needed at $y$. For $D_z$ require a fixed favourable return $r_z=(z,f(z))$. Without one, omit $D_z$.

\begin{prop}\label{loc:physics-remarks-104}\label{phys:dormantfp}
In the finite guarded graph the greatest family passing the following three tests is obtained by descending iteration from $K_z=A_z\cup D_z$ with at most $\sum_z|K_z|$ strict decreases. For a candidate family $W\subseteq K$, let $F(W)_z$ contain the $x\in K_z$ passing these tests.
\begin{enumerate}
\item From active $x$, every registered active diagnostic permits a funded return within the required time and in the same regime to $W_z\cap A_z$.
\item For dormant $x$, both $x$ and every registered dormant diagnostic admit a $P_{r_z}$ path into $W_{f(z)}\cap A_{f(z)}$. Any preceding hostile dwell must already have been certified on its entering or holding edge.
\item For every outgoing $e=(z,z')$, a $P_e(x,y)$ path reaches some $y\in W_{z'}$, with active destination required for a dormant source on $r_z$.
\end{enumerate}
Together with reachable activity and the registered recurrent demand for revisions, membership of the initial state in this family certifies structural return along every finite registered word.
\end{prop}
\begin{proof}\label{loc:physics-remarks-113}
Each path relation is fixed independently of $W$. Enlarging $W$ preserves all witnesses, so $F$ is monotone. The first iterate is contained in $K$, so each subsequent iterate is contained in its predecessor. A strict step deletes at least one state. Any feasible family $U$ satisfies $U\subseteq F(U)$, hence lies in every iterate by induction. At stabilisation the fixed point supplies every required return. Concatenate paths at their standardised endpoints. At each reached state the next required path has positive conditional probability. The finite product is positive, with no assertion about an infinite product. The same favourable edge, including its required revision mark, is used after dormant damage. An alternative bypass would change the test. Taking all $D_z$ empty and retaining the active data recovers the original operator.
\end{proof}

For a finite example, take a favourable active state $a$ and a hostile protected state $d$ with no hostile active state. Charge work and a precursor for closing a protective shell during a fixed preparation interval. The closing reaction has positive rate without advance information. At matched stocks, clamping the shell closed changes the damage rate from $10$ to $0\le h<10$. With a spontaneous opening rate of one the chance of no opening by time $.1$ is $e^{-.1}>3/4$. In the exposed mode the probability of damage by that time is $1-e^{-1}$ if the hazard remains fixed at $10$. If a switch at rate one can alter it, the chance of damage before both the switch and the deadline is
\[
 \int_0^{.1}10e^{-11t}\,\dd t=\frac{10}{11}(1-e^{-1.1})>1/4.
\]
This lower bound on damage suffices. During the hostile interval, use independent damage and premature-opening clocks of constant rates $h,k_g$. On return to favourable conditions, specify an internal sequence $d\to a'\to a$ paying for reactivation, replenishing reserve and restoring shell capacity. Include mildly damaged states $a_-,d_-$ with an active repair and a deferred favourable repair respectively, on the registered paths. Positive bounded rates and positive windows give positive probabilities for each finite ordered sequence by restricting the successive jumps to disjoint time slots and excluding other jumps. If the preparation and return probabilities are bounded below by $p_c,p_r>0$ on their respective conditional starts, a cycle with a hostile interval of length $L$ has probability at least
$p_c e^{-(h+k_g)L}p_r$.
Thus $\{a\},\{d\}$ is feasible with the preparation change required for revision. An active-only family fails on the hostile edge. A sudden change without preparation time can also defeat the protected construction. In either version a single restoration clock of rate $\eta$ competing with loss at rate $h$ gives a probability of success by time $T$ of $\eta F_T(\eta+h)$, positive for $\eta>0,T>0$ but tending to zero with $\eta$.

If every complete required return irreversibly spends at least $\rho>0$ of an indispensable stock, initial amount $e_0$, floor $e_{\min}$ and total pathwise receipts bounded by $I_{\max}$ give
$N\rho\le e_0+I_{\max}-e_{\min}$
by summing the prefix balance. Alternatively, a uniform net decrement $\epsilon$ after all receipts gives $e_N\le e_0-N\epsilon$ directly. For a diagnostic obstruction, require that from each state in the proposed core some registered diagnostic imposes this uniform net decrement on every qualifying return to the core. Iteration would force the stock below its floor, even if the diagnostic differs from state to state. Strict positivity of decrements permits a summable sequence such as $2^{-j}$. A mean bound permits unbounded support such as a geometric number of receipts. Neither yields a uniform pathwise cap.

\subsection{A hierarchy of mutual effects and collective dependence}
\label{phys:coupling}
At a fixed horizon and resolution, let $w_{ij}\in[0,1]$ be registered directed intervention effects on a common finite list of roles. For distinct $i,j$ take $b_{ij}$ to be the greatest path minimum from $i$ to $j$, zero if absent, and $m_{ij}=\min(b_{ij},b_{ji})$. Set $b_{ii}=m_{ii}=1$. Removing cycles cannot decrease a path minimum, so simple paths suffice. At any level $0<\lambda\le1$ two roles are mutually reachable along edges of weight at least $\lambda$ exactly when $m_{ij}\ge\lambda$. For $2\le |S|<|V|$ put
\[
 \alpha_S=\min_{i\ne j\in S}m_{ij},\qquad
 \beta_S=\max_{i\in S,\ j\notin S}m_{ij}.
\]
It follows that $S$ is an entire strongly connected component exactly at levels $\beta_S<\lambda\le\alpha_S$. An outside vertex lying on a connecting threshold path between two members would itself be mutually reachable with them. Thus the endpoints above suffice. All tied components are retained. The recurrence replacing $b_{ij}$ by $\max\{b_{ij},\min(b_{ik},b_{kj})\}$ successively for each $k$, starting at the edge weights and unit diagonal, computes these strengths. The inductive invariant allows just the vertices processed so far as internal vertices.

Each minimum and maximum is nonexpansive in the uniform norm. Edge errors at most $\delta$ therefore perturb $\alpha_S-\beta_S$ by at most $2\delta$. In particular, uniform convergence on a common inventory preserves a positive limiting gap. Relabelling preserves all components and their levels. For two internally uniform groups of at least two roles each and strength $a$ with reciprocal cross strength $0\le c<a$ and no other groups, each gap is $a-c$. The groups merge at level $c$ if $c>0$. If $c=0$, they remain separate at every positive level. If cross influence occurs solely by two independent clocks of rate $\rho$, the perturbed and disconnected laws couple up to the first cross proposal. Their total variation through $T$ is at most $1-e^{-2\rho T}$ despite any change of reachability at zero. Such a component is a candidate for the support test of Theorem~\ref{thm:o11-atlas}. The edge weights cannot certify joint physical feasibility, ancestry or independence from external supply.

A separate measurement records the path law $K(J)$ of the registered role vector for each enabled subset $J$ of the crossing channels, with matched starts and reservoirs. Independent ports each causing the same absorbing change at rate $\rho$ give probability $1-e^{-|J|\rho T}$ by multiplying no-change probabilities. For $100$ ports and one-port probability $.01$, removing a single port from the full set changes the probability by $.01(.99)^{99}\simeq.00370$, while removing all changes it by $1-(.99)^{100}\simeq.63397$. One-way effects suffice here. Activating all ports can give the same paths as disabling them all, even when responses to individual ports differ, as for $\dot y=a(\one_{\{1\in J\}}-\one_{\{2\in J\}})$ from zero with $a\ne0$. Conversely a change requiring all $n>1$ ports agrees with a null mechanism on empty and singleton tests. Missing joint interventions therefore need an independent restriction on interactions.

For a finite generator $Q^J$ and a projection $\pi$ onto the coarse space, equality of the row sums into each destination fibre among all states of each source fibre defines a coarse generator $\bar Q^J$. Indeed $Q^J(f\circ\pi)=(\bar Q^J f)\circ\pi$. Induction and the exponential series give the same intertwining for transitions. When two systems have the same coarse generator and matched projected initial laws, successive conditioning gives equal projected finite-dimensional distributions, hence equal right-continuous path laws on the coordinate sigma field. This argument applies separately to every corresponding $J$. The identical ports thus aggregate to rate $|J|\rho$. A rate of $100\rho$ alone reproduces only full exposure. Event labels can disappear under projection. In particular, assigning a sole constant-rate transition entirely to internal replacement or entirely to imported supply gives identical appearance histories, even with unlimited repetitions of the same observations.

\subsection{Distinguishing the first source, current function and access to work}
\label{phys:portassay}
The bounded model in Section~\ref{num:cuts} has four integer stocks $(K,M,E,P)\in\{0,1,2\}^4$ representing two operating parts, work and passive material. Let $A$ enable operation, $U$ enable work intake, $C$ enable an external builder and $I$ enable internal construction. All are binary. A share $\beta\in[0,1]$ is fixed before the interventions. For a state $(k,m,e,p)$ the following rates define the generator. Multiply the first five rows by $A$, omit infeasible moves and include both orders $(x,y)=(k,m),(m,k)$ in the two construction rows.
\[
 \begin{array}{lll}
 \text{change}&\text{rate}&\text{additional guard}\\\hline
 e\mapsto e+1&3Ukm&e<2\\
 p\mapsto p+1&s(2-p)&\\
 (x,e,p)\mapsto(x+1,e-1,p-1)&1.6I\beta y(2-x)&e,p>0\\
 x\mapsto x+1&1.6C(1-\beta)y(2-x)&\\
 e\mapsto e-1&.20 e&km>0\\
 x\mapsto x-1&.35 x&x=k,m\\
 e\mapsto e-1&.10 e&
 \end{array}
\]
The external builder obtains both its work and material outside the recorded stocks. Sum the rates of alternative transitions to each destination and place the negative total exit rate on the diagonal. The six cases in order are specified by
\[
 \begin{array}{l|cccc}
 &\beta&C&U&A\\\hline
 \text{internal}&1&0&1&1\\
 \text{external}&0&1&1&1\\
 \text{mixed}&1/2&1&1&1\\
 \text{external builder off}&0&0&1&1\\
 \text{internal, intake off}&1&0&0&1\\
 \text{disabled}&1&0&0&0
 \end{array}
 \qquad I=1,\quad s=1 .
\]
Use $(k_0,1,2,2)$ for $k_0=0,1,2$ and $T=2$ for the lesion and sham assays. In the mixed case the separate route test varies $I,C$ independently, leaving the rate of the other route unchanged.

Let $\nu$ be the initial row. For the unmodified generator $Q$ the functional pair score is $\nu e^{TQ}(A\one_{\{km>0\}})$. Multiply the indicator by $U$ for the intake route. The route can be available at a full store even though the next fuel packet cannot yet enter. The remnant indicator is $\one_{\{k+m>0\}}$. With a single unit of $M$ and no $K$ in the disabled severe case, only loss of that part affects the remnant, giving $e^{-.35 T}$. Functional and intake scores there are zero.

Instead, to count first restoration above $k_0<2$, restrict the generator to $k\le k_0$ retaining its original diagonal. For this killed matrix $L$ let $b_I,b_C$ be the exit columns to $k_0+1$ by the two sources. By \eqref{phys:qualify} their first-source masses are
\[
 \nu\int_0^T e^{tL} b_I\,\dd t,\qquad
 \nu\int_0^T e^{tL} b_C\,\dd t .
\]
They sum to the first-repair probability since no other upward transition exists. At $k_0=2$ both masses vanish. A trajectory may repair and then lose the part again. Conversely with $k_0=1$, retention need never reach two. The effect of deleting one source measures a change in a generator, whereas its first-source mass uses the unchanged competing generator. With two sources, either may compensate for the other. In particular with $k_0=0$ internal construction can use initial stores even with $U=0$. No intake or ordinary operation is possible while $k=0$, so turning off $U$ leaves its first-repair law exactly unchanged.

For the mutual effects use the start $(1,1,2,2)$ and set $I=A=C=U=1$ before intervention. Fix the share $\beta$, horizon $T$ and supply $s$ separately for each comparison in Section~\ref{num:cuts}. Register the four single-stock removals and separate disconnections of $C,U$. Endpoints are indicators for the two functional parts separately, positive stocks $E,P$ and the settings $C,U$ themselves. Take $w_{ij}$ for $i\ne j$ as the absolute change from the sham mean of indicator $j$ on intervention $i$. Interventions on the four stocks leave these settings unchanged. Thus even a powerful external builder cannot be grouped with the stocks by positive mutual reachability alone.

Finally, use two internal units starting at $(1,1,2,0)$ apiece with $U=A=I=1$, $\beta=1$ and common supply parameter $s\in\{.05,2\}$. In each direction add a transition with rate $.025 n$ for $n\in\{0,1,5,20\}$ whenever the donor has both parts and work and the recipient has space for passive material. Debit one donor work unit and add one recipient material unit from the external feed. The paired generator $Q_n$ contains these joint jumps and the two unchanged local generators. At $T=5$ simultaneous function uses the product of the pair indicators against $\nu e^{TQ_n}$. If $B$ contains just the off-diagonal transfer rates, no-transfer probability is $\nu e^{T(Q_n-B)}\one$. Expected transfer count is $\int_0^T\nu e^{tQ_n}B\one\,\dd t$ by integrating the instantaneous mean intensity. These three observables may respond differently. Opening more channels can supply missing material and exhaust the donor's work reserve. For a column \(f\) of continuation values, differentiation with respect to the rate multiplier gives
\[
 \frac{d}{dn}\nu e^{TQ_n}f
   =\int_0^T\nu e^{tQ_n}Q'_n e^{(T-t)Q_n}f\,\dd t .
\]
For this calculation allow $n$ to vary continuously and differentiate the convergent series for the finite matrix exponential, or integrate the derivative in $t$ of $e^{tQ_{n+h}}e^{(T-t)Q_n}$ before dividing by $h$. Each transfer term in the integrand compares continuation at the new state with continuation at the old state. The sign of the difference depends on both values. The observed supply-dependent comparison is evaluated in Section~\ref{num:cuts}.

\paragraph{Choice of product at a given state.}
At matched work and feedstock let $r_{uk}\ge0$ denote the rate of product $k$ under input $u$. For constant competing hazards and a positive total production rate, integrate the density of each first event. Conditional on production occurring first, the product distribution is the normalised row. All positive rows have the same normalised distribution exactly when every two-by-two minor vanishes. Proportionality of the rows proves necessity. Conversely, choose any positive pivot $r_{u_0k_0}$ and use
$r_{uk}r_{u_0k_0}=r_{uk_0}r_{u_0k}$.
Without a positive pivot, production never occurs. The conditional choice is undefined on a zero row. An input may change relative rates by delivering product-specific resources. Resolve those ports before inferring control. For hidden intervening state changes, use the full path experiment.

For two equally likely defects requiring opposite products and a single attempt of common probability $q_T$, a selector that identifies the defect scores $q_T$ while an independent fair selector scores $q_T/2$. This follows by conditioning on the attempt with the same prior and success rule in every arm. Compare all four combinations of an intact or scrambled internal selector and an informative or scrambled external signal. Internal selection alone gives the former score in both arms with intact internal routing and the latter in both scrambled arms. External selection alone transposes that table. For $q_T>0$ the two mixed arms therefore distinguish these two specified mechanisms. With redundant selectors the joint rule, including ties, determines the other entries. For example, a rule that uses either informative input when available scores $q_T$ in all but the doubly scrambled arm. The four scores alone need not identify a general selection mechanism. Identifying its supplier requires a separate provenance mark.

\subsection{Two clocks that lead to different establishment tests}
\label{phys:clocks}
For the periodic conversion system in Theorem~\ref{thm:v6-emergence-diagram}, let $m$ and $h$ be the mean and half-difference of the two net rates. With $m=-.4$, $h=2.4$ and conversion rate $q=.25$, the two half-periods $H=1,4$ give exponents in
$(-.103725,-.103715)$ and $(1.19615,1.19625)$.
Squaring the endpoints verifies $2.412984<r=\sqrt{h^2+q^2}<2.412986$. For the proposed endpoints $l,u$ of each interval, compare $\sinh((l-m+q)H)$ and $\sinh((u-m+q)H)$ with $q\sinh(rH)/r$, enclosing $r$ separately in numerator and denominator. For each positive argument $x$ here, sum through $x^{37}/37!$ in the odd series. The remaining terms total at most $(x^{37}/37!)(x/38)^2/[1-(x/38)^2]$ by the geometric ratio bound. Substitution puts the central quantity strictly between the two comparisons. This verifies the intervals by monotonicity in \eqref{eq:v6-floquet}.

For a single continuing lineage, the probability of $n$ successive returns with constant conditional return probability $p$ is $p^n$ by the chain rule. Independent replacement of a parent by a random number of qualified successors has a different criterion. For the charged lower process of Theorem~\ref{thm:v8-branching-establishment}, take bud and recharge rates $10,10$, competing loss rate $1$ and qualification probability $1/2$. Substituting $a=b=10/11$ and $\sigma=1/2$ gives $M=55/21$ and survival $(a\sigma+ab-1)/(ab\sigma)=17/25$. With both rates one, $a=b=1/2$ gives $M=1/3$ and extinction. If the parent starts uncharged, its expected offspring count also includes the probability of successful initial recharge. With recharge $10$, loss $1$, qualification $.9$ and bud rate $v$, the mean becomes
\[
 b\frac{a\sigma}{1-ab}=\frac{.9\cdot10v}{v+11}
\]
by conditioning on the first recharge. The means at $v=10,1$ are $30/7$ and $3/4$, respectively. These comparisons require separate supplies and independent restarts in each lower process.

The physical question is what remains available after a paid
change. Repeated revision by one individual requires that it
retain or restore the means to revise again. A lineage can also continue through descendants that inherit
those means, even when every parent dies. The return and establishment
tests quantify these possibilities under specified challenges,
work supplies and rules of descent. Identifying either capacity
with life requires an independent biological criterion. Likewise,
a selective intervention that changes the action chosen by a
funded model can establish causal use of the intervened readout. Relating that use to experience
requires independent psychophysical evidence.

\FloatBarrier\Needspace{13\baselineskip}
\bookmarksetup{startatroot}
\phantomsection
\addcontentsline{toc}{section}{References}
\setlength{\bibsep}{3.5pt plus 1pt minus .5pt}
\bibliographystyle{tmlr}
\bibliography{references}
\end{document}